\documentclass[11pt,a4paper]{article}

\usepackage[T1]{fontenc}
\usepackage{lmodern}

\usepackage{amsmath,amssymb,amsthm}
\newtheorem{proposition}{Proposition}

\usepackage{graphicx}
\usepackage{booktabs}
\usepackage{adjustbox}
\usepackage{xcolor}
\usepackage{enumitem}
\usepackage[section]{placeins}

\usepackage{pgfplots}
\pgfplotsset{compat=1.16}

\usepackage[numbers,sort&compress]{natbib}

\usepackage[hidelinks]{hyperref}
\usepackage{url}

\usepackage{listings}
\usepackage{lineno}

\usepackage[margin=1in]{geometry}
\newcommand{\pndef}[2]{%
    \expandafter\def\csname pn@#1\endcsname{#2}%
}
\newcommand{\pn}[1]{%
    \ifcsname pn@#1\endcsname
        \csname pn@#1\endcsname
    \else
        \textcolor{red}{\texttt{??\detokenize{#1}}}%
    \fi
}

\IfFileExists{generated/numbers.tex}
    {
\pndef{audit/analysable}{398}
\pndef{audit/confirmed}{35}
\pndef{audit/confirmed/pct}{8.8}
\pndef{audit/confirmed/pctadam}{18}
\pndef{audit/confirmedaux}{1}
\pndef{audit/confirmedmain}{28}
\pndef{audit/confirmedmain/pct}{7.0}
\pndef{audit/confirmedsmall}{6}
\pndef{audit/flagged}{92}
\pndef{audit/label/adamindirect}{10}
\pndef{audit/label/adamnowd}{85}
\pndef{audit/label/adamwdliteral}{18}
\pndef{audit/label/adamwdunresolved}{11}
\pndef{audit/label/adamwdvariable}{53}
\pndef{audit/label/adamwdvarzero}{19}
\pndef{audit/label/adamwonly}{51}
\pndef{audit/label/nocode}{27}
\pndef{audit/label/other}{73}
\pndef{audit/label/sgdonly}{78}
\pndef{audit/level/A}{17}
\pndef{audit/level/B}{0}
\pndef{audit/level/BorC}{4}
\pndef{audit/level/C}{4}
\pndef{audit/level/n}{28}
\pndef{audit/level/unresolved}{7}
\pndef{audit/likely}{2}
\pndef{audit/nocode}{27}
\pndef{audit/notaffected}{29}
\pndef{audit/state/kept}{9}
\pndef{audit/state/reset}{17}
\pndef{audit/total}{425}
\pndef{audit/unclear}{26}
\pndef{audit/upper}{63}
\pndef{audit/upper/pct}{15.8}
\pndef{audit/usesadam}{196}
\pndef{audit/verified}{92}
\pndef{cglb2/bare/adamw/af}{-14.6}
\pndef{cglb2/bare/adamw/afabs}{14.6}
\pndef{cglb2/bare/adamw/afabssd}{3.3}
\pndef{cglb2/bare/adamw/afsd}{3.3}
\pndef{cglb2/bare/adamw/ap}{80.9}
\pndef{cglb2/bare/adamw/apsd}{3.1}
\pndef{cglb2/bare/adamw/end}{80.3}
\pndef{cglb2/bare/adamw/endsd}{3.2}
\pndef{cglb2/bare/adamw/erasure}{-0.0}
\pndef{cglb2/bare/adamw/erasurepair/ci}{[0.0, 0.0]}
\pndef{cglb2/bare/adamw/erasurepair/diff}{0.0}
\pndef{cglb2/bare/adamw/erasurepair/hw}{0.0}
\pndef{cglb2/bare/adamw/erasurepair/n}{5}
\pndef{cglb2/bare/adamw/erasurepair/p}{0.141}
\pndef{cglb2/bare/adamw/erasurepair/wins}{1/5}
\pndef{cglb2/bare/adamw/erasuresd}{0.0}
\pndef{cglb2/bare/adamw/floss}{-0.3}
\pndef{cglb2/bare/adamw/flosssd}{0.6}
\pndef{cglb2/bare/adamw/maxdev}{0.00}
\pndef{cglb2/bare/adamw/misfit}{10.2}
\pndef{cglb2/bare/adamw/misfitsd}{3.4}
\pndef{cglb2/bare/adamw/n}{5}
\pndef{cglb2/bare/adamw/norm}{0.469}
\pndef{cglb2/bare/adamw/normsd}{0.000}
\pndef{cglb2/bare/adamw/probeend}{90.2}
\pndef{cglb2/bare/adamw/probeendsd}{0.3}
\pndef{cglb2/bare/adamw/probefinal}{90.5}
\pndef{cglb2/bare/adamw/probefinalsd}{0.4}
\pndef{cglb2/bare/adamw/recovered}{77}
\pndef{cglb2/bare/adamw/repro}{5/5}
\pndef{cglb2/bare/adamw/restored}{80.3}
\pndef{cglb2/bare/adamw/restoredsd}{3.2}
\pndef{cglb2/bare/default/af}{-40.4}
\pndef{cglb2/bare/default/afabs}{40.4}
\pndef{cglb2/bare/default/afabssd}{2.0}
\pndef{cglb2/bare/default/afsd}{2.0}
\pndef{cglb2/bare/default/ap}{56.1}
\pndef{cglb2/bare/default/apsd}{2.0}
\pndef{cglb2/bare/default/end}{54.8}
\pndef{cglb2/bare/default/endsd}{2.1}
\pndef{cglb2/bare/default/erasure}{-0.4}
\pndef{cglb2/bare/default/erasurepair/ci}{[$-$2.5, $+$1.8]}
\pndef{cglb2/bare/default/erasurepair/diff}{$-$0.4}
\pndef{cglb2/bare/default/erasurepair/hw}{2.2}
\pndef{cglb2/bare/default/erasurepair/n}{5}
\pndef{cglb2/bare/default/erasurepair/p}{0.659}
\pndef{cglb2/bare/default/erasurepair/wins}{1/5}
\pndef{cglb2/bare/default/erasuresd}{1.7}
\pndef{cglb2/bare/default/floss}{3.5}
\pndef{cglb2/bare/default/flosssd}{0.6}
\pndef{cglb2/bare/default/maxdev}{0.00}
\pndef{cglb2/bare/default/misfit}{34.0}
\pndef{cglb2/bare/default/misfitsd}{2.1}
\pndef{cglb2/bare/default/n}{5}
\pndef{cglb2/bare/default/norm}{0.136}
\pndef{cglb2/bare/default/normsd}{0.011}
\pndef{cglb2/bare/default/probeend}{91.9}
\pndef{cglb2/bare/default/probeendsd}{0.4}
\pndef{cglb2/bare/default/probefinal}{88.4}
\pndef{cglb2/bare/default/probefinalsd}{0.6}
\pndef{cglb2/bare/default/repro}{5/5}
\pndef{cglb2/bare/default/restored}{54.4}
\pndef{cglb2/bare/default/restoredsd}{2.1}
\pndef{cglb2/bare/masked/af}{-32.8}
\pndef{cglb2/bare/masked/afabs}{32.8}
\pndef{cglb2/bare/masked/afabssd}{2.5}
\pndef{cglb2/bare/masked/afsd}{2.5}
\pndef{cglb2/bare/masked/ap}{63.3}
\pndef{cglb2/bare/masked/apsd}{2.7}
\pndef{cglb2/bare/masked/end}{62.4}
\pndef{cglb2/bare/masked/endsd}{2.6}
\pndef{cglb2/bare/masked/erasure}{-0.1}
\pndef{cglb2/bare/masked/erasurepair/ci}{[$-$0.1, 0.0]}
\pndef{cglb2/bare/masked/erasurepair/diff}{$-$0.1}
\pndef{cglb2/bare/masked/erasurepair/hw}{0.1}
\pndef{cglb2/bare/masked/erasurepair/n}{5}
\pndef{cglb2/bare/masked/erasurepair/p}{0.101}
\pndef{cglb2/bare/masked/erasurepair/wins}{1/5}
\pndef{cglb2/bare/masked/erasuresd}{0.1}
\pndef{cglb2/bare/masked/floss}{3.1}
\pndef{cglb2/bare/masked/flosssd}{1.2}
\pndef{cglb2/bare/masked/maxdev}{0.01}
\pndef{cglb2/bare/masked/misfit}{25.2}
\pndef{cglb2/bare/masked/misfitsd}{3.1}
\pndef{cglb2/bare/masked/n}{5}
\pndef{cglb2/bare/masked/norm}{1.003}
\pndef{cglb2/bare/masked/normsd}{0.000}
\pndef{cglb2/bare/masked/probeend}{90.6}
\pndef{cglb2/bare/masked/probeendsd}{0.8}
\pndef{cglb2/bare/masked/probefinal}{87.5}
\pndef{cglb2/bare/masked/probefinalsd}{0.7}
\pndef{cglb2/bare/masked/recovered}{22}
\pndef{cglb2/bare/masked/repro}{5/5}
\pndef{cglb2/bare/masked/restored}{62.3}
\pndef{cglb2/bare/masked/restoredsd}{2.7}
\pndef{cglb2/bare/nodecay/af}{-7.3}
\pndef{cglb2/bare/nodecay/afabs}{7.3}
\pndef{cglb2/bare/nodecay/afabssd}{1.6}
\pndef{cglb2/bare/nodecay/afsd}{1.6}
\pndef{cglb2/bare/nodecay/ap}{88.2}
\pndef{cglb2/bare/nodecay/apsd}{1.5}
\pndef{cglb2/bare/nodecay/end}{87.9}
\pndef{cglb2/bare/nodecay/endsd}{1.5}
\pndef{cglb2/bare/nodecay/erasure}{-0.0}
\pndef{cglb2/bare/nodecay/erasurepair/ci}{[$-$0.1, 0.0]}
\pndef{cglb2/bare/nodecay/erasurepair/diff}{0.0}
\pndef{cglb2/bare/nodecay/erasurepair/hw}{0.0}
\pndef{cglb2/bare/nodecay/erasurepair/n}{5}
\pndef{cglb2/bare/nodecay/erasurepair/p}{0.085}
\pndef{cglb2/bare/nodecay/erasurepair/wins}{0/5}
\pndef{cglb2/bare/nodecay/erasuresd}{0.0}
\pndef{cglb2/bare/nodecay/floss}{0.1}
\pndef{cglb2/bare/nodecay/flosssd}{0.9}
\pndef{cglb2/bare/nodecay/maxdev}{0.00}
\pndef{cglb2/bare/nodecay/misfit}{2.4}
\pndef{cglb2/bare/nodecay/misfitsd}{1.8}
\pndef{cglb2/bare/nodecay/n}{5}
\pndef{cglb2/bare/nodecay/norm}{1.001}
\pndef{cglb2/bare/nodecay/normsd}{0.000}
\pndef{cglb2/bare/nodecay/probeend}{90.4}
\pndef{cglb2/bare/nodecay/probeendsd}{0.4}
\pndef{cglb2/bare/nodecay/probefinal}{90.3}
\pndef{cglb2/bare/nodecay/probefinalsd}{0.8}
\pndef{cglb2/bare/nodecay/repro}{5/5}
\pndef{cglb2/bare/nodecay/restored}{87.9}
\pndef{cglb2/bare/nodecay/restoredsd}{1.5}
\pndef{cglb2/cglb_commit}{0c72c93c0a9db777c43a13870392733c6c2a48f5 (2024-11-15, latest commit of https://github.com/QueuQ/CGLB at the time of the runs); The pre-image of tools/cglb/dgl2.patch matches this commit exactly for both files it changes.}
\pndef{cglb2/env}{torch 2.7.1+cu128 dgl 2.4.0 cuda 12.8}
\pndef{cglb2/lwf/adamw/af}{-13.0}
\pndef{cglb2/lwf/adamw/afabs}{13.0}
\pndef{cglb2/lwf/adamw/afabssd}{1.9}
\pndef{cglb2/lwf/adamw/afsd}{1.9}
\pndef{cglb2/lwf/adamw/ap}{82.6}
\pndef{cglb2/lwf/adamw/apsd}{1.7}
\pndef{cglb2/lwf/adamw/end}{82.1}
\pndef{cglb2/lwf/adamw/endsd}{1.8}
\pndef{cglb2/lwf/adamw/erasure}{-2.7}
\pndef{cglb2/lwf/adamw/erasurepair/ci}{[$-$4.8, $-$0.5]}
\pndef{cglb2/lwf/adamw/erasurepair/diff}{$-$2.7}
\pndef{cglb2/lwf/adamw/erasurepair/hw}{2.2}
\pndef{cglb2/lwf/adamw/erasurepair/n}{5}
\pndef{cglb2/lwf/adamw/erasurepair/p}{0.026}
\pndef{cglb2/lwf/adamw/erasurepair/wins}{0/5}
\pndef{cglb2/lwf/adamw/erasuresd}{1.7}
\pndef{cglb2/lwf/adamw/floss}{0.1}
\pndef{cglb2/lwf/adamw/flosssd}{0.4}
\pndef{cglb2/lwf/adamw/maxdev}{0.00}
\pndef{cglb2/lwf/adamw/misfit}{9.3}
\pndef{cglb2/lwf/adamw/misfitsd}{3.1}
\pndef{cglb2/lwf/adamw/n}{5}
\pndef{cglb2/lwf/adamw/norm}{0.353}
\pndef{cglb2/lwf/adamw/normsd}{0.012}
\pndef{cglb2/lwf/adamw/probeend}{88.9}
\pndef{cglb2/lwf/adamw/probeendsd}{0.4}
\pndef{cglb2/lwf/adamw/probefinal}{88.8}
\pndef{cglb2/lwf/adamw/probefinalsd}{0.6}
\pndef{cglb2/lwf/adamw/recovered}{72}
\pndef{cglb2/lwf/adamw/repro}{5/5}
\pndef{cglb2/lwf/adamw/restored}{79.5}
\pndef{cglb2/lwf/adamw/restoredsd}{2.6}
\pndef{cglb2/lwf/default/af}{-33.6}
\pndef{cglb2/lwf/default/afabs}{33.6}
\pndef{cglb2/lwf/default/afabssd}{2.5}
\pndef{cglb2/lwf/default/afsd}{2.5}
\pndef{cglb2/lwf/default/ap}{62.1}
\pndef{cglb2/lwf/default/apsd}{1.9}
\pndef{cglb2/lwf/default/end}{61.2}
\pndef{cglb2/lwf/default/endsd}{2.2}
\pndef{cglb2/lwf/default/erasure}{1.8}
\pndef{cglb2/lwf/default/erasurepair/ci}{[$-$2.4, $+$5.9]}
\pndef{cglb2/lwf/default/erasurepair/diff}{$+$1.8}
\pndef{cglb2/lwf/default/erasurepair/hw}{4.1}
\pndef{cglb2/lwf/default/erasurepair/n}{5}
\pndef{cglb2/lwf/default/erasurepair/p}{0.302}
\pndef{cglb2/lwf/default/erasurepair/wins}{4/5}
\pndef{cglb2/lwf/default/erasuresd}{3.3}
\pndef{cglb2/lwf/default/floss}{3.4}
\pndef{cglb2/lwf/default/flosssd}{1.3}
\pndef{cglb2/lwf/default/maxdev}{0.00}
\pndef{cglb2/lwf/default/misfit}{24.2}
\pndef{cglb2/lwf/default/misfitsd}{6.2}
\pndef{cglb2/lwf/default/n}{5}
\pndef{cglb2/lwf/default/norm}{0.402}
\pndef{cglb2/lwf/default/normsd}{0.084}
\pndef{cglb2/lwf/default/probeend}{90.7}
\pndef{cglb2/lwf/default/probeendsd}{0.8}
\pndef{cglb2/lwf/default/probefinal}{87.2}
\pndef{cglb2/lwf/default/probefinalsd}{1.8}
\pndef{cglb2/lwf/default/repro}{5/5}
\pndef{cglb2/lwf/default/restored}{63.0}
\pndef{cglb2/lwf/default/restoredsd}{4.6}
\pndef{cglb2/lwf/masked/af}{-24.6}
\pndef{cglb2/lwf/masked/afabs}{24.6}
\pndef{cglb2/lwf/masked/afabssd}{2.8}
\pndef{cglb2/lwf/masked/afsd}{2.8}
\pndef{cglb2/lwf/masked/ap}{70.6}
\pndef{cglb2/lwf/masked/apsd}{2.3}
\pndef{cglb2/lwf/masked/end}{69.8}
\pndef{cglb2/lwf/masked/endsd}{2.5}
\pndef{cglb2/lwf/masked/erasure}{2.7}
\pndef{cglb2/lwf/masked/erasurepair/ci}{[$-$1.7, $+$7.2]}
\pndef{cglb2/lwf/masked/erasurepair/diff}{$+$2.7}
\pndef{cglb2/lwf/masked/erasurepair/hw}{4.4}
\pndef{cglb2/lwf/masked/erasurepair/n}{5}
\pndef{cglb2/lwf/masked/erasurepair/p}{0.160}
\pndef{cglb2/lwf/masked/erasurepair/wins}{3/5}
\pndef{cglb2/lwf/masked/erasuresd}{3.6}
\pndef{cglb2/lwf/masked/floss}{3.2}
\pndef{cglb2/lwf/masked/flosssd}{1.5}
\pndef{cglb2/lwf/masked/maxdev}{0.00}
\pndef{cglb2/lwf/masked/misfit}{14.4}
\pndef{cglb2/lwf/masked/misfitsd}{5.5}
\pndef{cglb2/lwf/masked/n}{5}
\pndef{cglb2/lwf/masked/norm}{0.533}
\pndef{cglb2/lwf/masked/normsd}{0.112}
\pndef{cglb2/lwf/masked/probeend}{90.2}
\pndef{cglb2/lwf/masked/probeendsd}{0.8}
\pndef{cglb2/lwf/masked/probefinal}{87.0}
\pndef{cglb2/lwf/masked/probefinalsd}{1.6}
\pndef{cglb2/lwf/masked/recovered}{30}
\pndef{cglb2/lwf/masked/repro}{5/5}
\pndef{cglb2/lwf/masked/restored}{72.6}
\pndef{cglb2/lwf/masked/restoredsd}{4.3}
\pndef{cglb2/lwf/nodecay/af}{-4.4}
\pndef{cglb2/lwf/nodecay/afabs}{4.4}
\pndef{cglb2/lwf/nodecay/afabssd}{1.1}
\pndef{cglb2/lwf/nodecay/afsd}{1.1}
\pndef{cglb2/lwf/nodecay/ap}{90.5}
\pndef{cglb2/lwf/nodecay/apsd}{0.9}
\pndef{cglb2/lwf/nodecay/end}{90.3}
\pndef{cglb2/lwf/nodecay/endsd}{0.9}
\pndef{cglb2/lwf/nodecay/erasure}{0.3}
\pndef{cglb2/lwf/nodecay/erasurepair/ci}{[$-$1.7, $+$2.2]}
\pndef{cglb2/lwf/nodecay/erasurepair/diff}{$+$0.3}
\pndef{cglb2/lwf/nodecay/erasurepair/hw}{1.9}
\pndef{cglb2/lwf/nodecay/erasurepair/n}{5}
\pndef{cglb2/lwf/nodecay/erasurepair/p}{0.731}
\pndef{cglb2/lwf/nodecay/erasurepair/wins}{4/5}
\pndef{cglb2/lwf/nodecay/erasuresd}{1.5}
\pndef{cglb2/lwf/nodecay/floss}{0.7}
\pndef{cglb2/lwf/nodecay/flosssd}{0.4}
\pndef{cglb2/lwf/nodecay/maxdev}{0.00}
\pndef{cglb2/lwf/nodecay/misfit}{-1.6}
\pndef{cglb2/lwf/nodecay/misfitsd}{1.9}
\pndef{cglb2/lwf/nodecay/n}{5}
\pndef{cglb2/lwf/nodecay/norm}{0.750}
\pndef{cglb2/lwf/nodecay/normsd}{0.036}
\pndef{cglb2/lwf/nodecay/probeend}{89.6}
\pndef{cglb2/lwf/nodecay/probeendsd}{0.3}
\pndef{cglb2/lwf/nodecay/probefinal}{88.9}
\pndef{cglb2/lwf/nodecay/probefinalsd}{0.6}
\pndef{cglb2/lwf/nodecay/repro}{5/5}
\pndef{cglb2/lwf/nodecay/restored}{90.5}
\pndef{cglb2/lwf/nodecay/restoredsd}{1.9}
\pndef{cglb2d/bare/adamw-vs-default/ap/ci}{[$+$18.7, $+$30.9]}
\pndef{cglb2d/bare/adamw-vs-default/ap/diff}{$+$24.8}
\pndef{cglb2d/bare/adamw-vs-default/ap/hw}{6.1}
\pndef{cglb2d/bare/adamw-vs-default/ap/n}{5}
\pndef{cglb2d/bare/adamw-vs-default/ap/p}{$<$0.001}
\pndef{cglb2d/bare/adamw-vs-default/ap/wins}{5/5}
\pndef{cglb2d/bare/adamw-vs-masked/ap/ci}{[$+$14.6, $+$20.6]}
\pndef{cglb2d/bare/adamw-vs-masked/ap/diff}{$+$17.6}
\pndef{cglb2d/bare/adamw-vs-masked/ap/hw}{3.0}
\pndef{cglb2d/bare/adamw-vs-masked/ap/n}{5}
\pndef{cglb2d/bare/adamw-vs-masked/ap/p}{$<$0.001}
\pndef{cglb2d/bare/adamw-vs-masked/ap/wins}{5/5}
\pndef{cglb2d/bare/adamw-vs-nodecay/ap/ci}{[$-$12.2, $-$2.6]}
\pndef{cglb2d/bare/adamw-vs-nodecay/ap/diff}{$-$7.4}
\pndef{cglb2d/bare/adamw-vs-nodecay/ap/hw}{4.8}
\pndef{cglb2d/bare/adamw-vs-nodecay/ap/n}{5}
\pndef{cglb2d/bare/adamw-vs-nodecay/ap/p}{0.013}
\pndef{cglb2d/bare/adamw-vs-nodecay/ap/wins}{0/5}
\pndef{cglb2d/bare/default-vs-adamw/ap/ci}{[$-$30.9, $-$18.7]}
\pndef{cglb2d/bare/default-vs-adamw/ap/diff}{$-$24.8}
\pndef{cglb2d/bare/default-vs-adamw/ap/hw}{6.1}
\pndef{cglb2d/bare/default-vs-adamw/ap/n}{5}
\pndef{cglb2d/bare/default-vs-adamw/ap/p}{$<$0.001}
\pndef{cglb2d/bare/default-vs-adamw/ap/wins}{0/5}
\pndef{cglb2d/bare/default-vs-masked/ap/ci}{[$-$12.2, $-$2.2]}
\pndef{cglb2d/bare/default-vs-masked/ap/diff}{$-$7.2}
\pndef{cglb2d/bare/default-vs-masked/ap/hw}{5.0}
\pndef{cglb2d/bare/default-vs-masked/ap/n}{5}
\pndef{cglb2d/bare/default-vs-masked/ap/p}{0.017}
\pndef{cglb2d/bare/default-vs-masked/ap/wins}{0/5}
\pndef{cglb2d/bare/default-vs-nodecay/ap/ci}{[$-$34.9, $-$29.5]}
\pndef{cglb2d/bare/default-vs-nodecay/ap/diff}{$-$32.2}
\pndef{cglb2d/bare/default-vs-nodecay/ap/hw}{2.7}
\pndef{cglb2d/bare/default-vs-nodecay/ap/n}{5}
\pndef{cglb2d/bare/default-vs-nodecay/ap/p}{$<$0.001}
\pndef{cglb2d/bare/default-vs-nodecay/ap/wins}{0/5}
\pndef{cglb2d/bare/masked-vs-adamw/ap/ci}{[$-$20.6, $-$14.6]}
\pndef{cglb2d/bare/masked-vs-adamw/ap/diff}{$-$17.6}
\pndef{cglb2d/bare/masked-vs-adamw/ap/hw}{3.0}
\pndef{cglb2d/bare/masked-vs-adamw/ap/n}{5}
\pndef{cglb2d/bare/masked-vs-adamw/ap/p}{$<$0.001}
\pndef{cglb2d/bare/masked-vs-adamw/ap/wins}{0/5}
\pndef{cglb2d/bare/masked-vs-default/ap/ci}{[$+$2.2, $+$12.2]}
\pndef{cglb2d/bare/masked-vs-default/ap/diff}{$+$7.2}
\pndef{cglb2d/bare/masked-vs-default/ap/hw}{5.0}
\pndef{cglb2d/bare/masked-vs-default/ap/n}{5}
\pndef{cglb2d/bare/masked-vs-default/ap/p}{0.017}
\pndef{cglb2d/bare/masked-vs-default/ap/wins}{5/5}
\pndef{cglb2d/bare/masked-vs-nodecay/ap/ci}{[$-$28.7, $-$21.3]}
\pndef{cglb2d/bare/masked-vs-nodecay/ap/diff}{$-$25.0}
\pndef{cglb2d/bare/masked-vs-nodecay/ap/hw}{3.7}
\pndef{cglb2d/bare/masked-vs-nodecay/ap/n}{5}
\pndef{cglb2d/bare/masked-vs-nodecay/ap/p}{$<$0.001}
\pndef{cglb2d/bare/masked-vs-nodecay/ap/wins}{0/5}
\pndef{cglb2d/bare/nodecay-vs-adamw/ap/ci}{[$+$2.6, $+$12.2]}
\pndef{cglb2d/bare/nodecay-vs-adamw/ap/diff}{$+$7.4}
\pndef{cglb2d/bare/nodecay-vs-adamw/ap/hw}{4.8}
\pndef{cglb2d/bare/nodecay-vs-adamw/ap/n}{5}
\pndef{cglb2d/bare/nodecay-vs-adamw/ap/p}{0.013}
\pndef{cglb2d/bare/nodecay-vs-adamw/ap/wins}{5/5}
\pndef{cglb2d/bare/nodecay-vs-default/ap/ci}{[$+$29.5, $+$34.9]}
\pndef{cglb2d/bare/nodecay-vs-default/ap/diff}{$+$32.2}
\pndef{cglb2d/bare/nodecay-vs-default/ap/hw}{2.7}
\pndef{cglb2d/bare/nodecay-vs-default/ap/n}{5}
\pndef{cglb2d/bare/nodecay-vs-default/ap/p}{$<$0.001}
\pndef{cglb2d/bare/nodecay-vs-default/ap/wins}{5/5}
\pndef{cglb2d/bare/nodecay-vs-masked/ap/ci}{[$+$21.3, $+$28.7]}
\pndef{cglb2d/bare/nodecay-vs-masked/ap/diff}{$+$25.0}
\pndef{cglb2d/bare/nodecay-vs-masked/ap/hw}{3.7}
\pndef{cglb2d/bare/nodecay-vs-masked/ap/n}{5}
\pndef{cglb2d/bare/nodecay-vs-masked/ap/p}{$<$0.001}
\pndef{cglb2d/bare/nodecay-vs-masked/ap/wins}{5/5}
\pndef{cglb2d/lwf/adamw-vs-default/ap/ci}{[$+$18.4, $+$22.6]}
\pndef{cglb2d/lwf/adamw-vs-default/ap/diff}{$+$20.5}
\pndef{cglb2d/lwf/adamw-vs-default/ap/hw}{2.1}
\pndef{cglb2d/lwf/adamw-vs-default/ap/n}{5}
\pndef{cglb2d/lwf/adamw-vs-default/ap/p}{$<$0.001}
\pndef{cglb2d/lwf/adamw-vs-default/ap/wins}{5/5}
\pndef{cglb2d/lwf/adamw-vs-masked/ap/ci}{[$+$8.2, $+$15.8]}
\pndef{cglb2d/lwf/adamw-vs-masked/ap/diff}{$+$12.0}
\pndef{cglb2d/lwf/adamw-vs-masked/ap/hw}{3.8}
\pndef{cglb2d/lwf/adamw-vs-masked/ap/n}{5}
\pndef{cglb2d/lwf/adamw-vs-masked/ap/p}{$<$0.001}
\pndef{cglb2d/lwf/adamw-vs-masked/ap/wins}{5/5}
\pndef{cglb2d/lwf/adamw-vs-nodecay/ap/ci}{[$-$9.6, $-$6.0]}
\pndef{cglb2d/lwf/adamw-vs-nodecay/ap/diff}{$-$7.8}
\pndef{cglb2d/lwf/adamw-vs-nodecay/ap/hw}{1.8}
\pndef{cglb2d/lwf/adamw-vs-nodecay/ap/n}{5}
\pndef{cglb2d/lwf/adamw-vs-nodecay/ap/p}{$<$0.001}
\pndef{cglb2d/lwf/adamw-vs-nodecay/ap/wins}{0/5}
\pndef{cglb2d/lwf/default-vs-adamw/ap/ci}{[$-$22.6, $-$18.4]}
\pndef{cglb2d/lwf/default-vs-adamw/ap/diff}{$-$20.5}
\pndef{cglb2d/lwf/default-vs-adamw/ap/hw}{2.1}
\pndef{cglb2d/lwf/default-vs-adamw/ap/n}{5}
\pndef{cglb2d/lwf/default-vs-adamw/ap/p}{$<$0.001}
\pndef{cglb2d/lwf/default-vs-adamw/ap/wins}{0/5}
\pndef{cglb2d/lwf/default-vs-masked/ap/ci}{[$-$10.9, $-$6.0]}
\pndef{cglb2d/lwf/default-vs-masked/ap/diff}{$-$8.5}
\pndef{cglb2d/lwf/default-vs-masked/ap/hw}{2.5}
\pndef{cglb2d/lwf/default-vs-masked/ap/n}{5}
\pndef{cglb2d/lwf/default-vs-masked/ap/p}{$<$0.001}
\pndef{cglb2d/lwf/default-vs-masked/ap/wins}{0/5}
\pndef{cglb2d/lwf/default-vs-nodecay/ap/ci}{[$-$30.0, $-$26.6]}
\pndef{cglb2d/lwf/default-vs-nodecay/ap/diff}{$-$28.3}
\pndef{cglb2d/lwf/default-vs-nodecay/ap/hw}{1.7}
\pndef{cglb2d/lwf/default-vs-nodecay/ap/n}{5}
\pndef{cglb2d/lwf/default-vs-nodecay/ap/p}{$<$0.001}
\pndef{cglb2d/lwf/default-vs-nodecay/ap/wins}{0/5}
\pndef{cglb2d/lwf/masked-vs-adamw/ap/ci}{[$-$15.8, $-$8.2]}
\pndef{cglb2d/lwf/masked-vs-adamw/ap/diff}{$-$12.0}
\pndef{cglb2d/lwf/masked-vs-adamw/ap/hw}{3.8}
\pndef{cglb2d/lwf/masked-vs-adamw/ap/n}{5}
\pndef{cglb2d/lwf/masked-vs-adamw/ap/p}{$<$0.001}
\pndef{cglb2d/lwf/masked-vs-adamw/ap/wins}{0/5}
\pndef{cglb2d/lwf/masked-vs-default/ap/ci}{[$+$6.0, $+$10.9]}
\pndef{cglb2d/lwf/masked-vs-default/ap/diff}{$+$8.5}
\pndef{cglb2d/lwf/masked-vs-default/ap/hw}{2.5}
\pndef{cglb2d/lwf/masked-vs-default/ap/n}{5}
\pndef{cglb2d/lwf/masked-vs-default/ap/p}{$<$0.001}
\pndef{cglb2d/lwf/masked-vs-default/ap/wins}{5/5}
\pndef{cglb2d/lwf/masked-vs-nodecay/ap/ci}{[$-$22.1, $-$17.6]}
\pndef{cglb2d/lwf/masked-vs-nodecay/ap/diff}{$-$19.8}
\pndef{cglb2d/lwf/masked-vs-nodecay/ap/hw}{2.3}
\pndef{cglb2d/lwf/masked-vs-nodecay/ap/n}{5}
\pndef{cglb2d/lwf/masked-vs-nodecay/ap/p}{$<$0.001}
\pndef{cglb2d/lwf/masked-vs-nodecay/ap/wins}{0/5}
\pndef{cglb2d/lwf/nodecay-vs-adamw/ap/ci}{[$+$6.0, $+$9.6]}
\pndef{cglb2d/lwf/nodecay-vs-adamw/ap/diff}{$+$7.8}
\pndef{cglb2d/lwf/nodecay-vs-adamw/ap/hw}{1.8}
\pndef{cglb2d/lwf/nodecay-vs-adamw/ap/n}{5}
\pndef{cglb2d/lwf/nodecay-vs-adamw/ap/p}{$<$0.001}
\pndef{cglb2d/lwf/nodecay-vs-adamw/ap/wins}{5/5}
\pndef{cglb2d/lwf/nodecay-vs-default/ap/ci}{[$+$26.6, $+$30.0]}
\pndef{cglb2d/lwf/nodecay-vs-default/ap/diff}{$+$28.3}
\pndef{cglb2d/lwf/nodecay-vs-default/ap/hw}{1.7}
\pndef{cglb2d/lwf/nodecay-vs-default/ap/n}{5}
\pndef{cglb2d/lwf/nodecay-vs-default/ap/p}{$<$0.001}
\pndef{cglb2d/lwf/nodecay-vs-default/ap/wins}{5/5}
\pndef{cglb2d/lwf/nodecay-vs-masked/ap/ci}{[$+$17.6, $+$22.1]}
\pndef{cglb2d/lwf/nodecay-vs-masked/ap/diff}{$+$19.8}
\pndef{cglb2d/lwf/nodecay-vs-masked/ap/hw}{2.3}
\pndef{cglb2d/lwf/nodecay-vs-masked/ap/n}{5}
\pndef{cglb2d/lwf/nodecay-vs-masked/ap/p}{$<$0.001}
\pndef{cglb2d/lwf/nodecay-vs-masked/ap/wins}{5/5}
\pndef{e10/chance/hybridhh}{20.0}
\pndef{e10/chance/layeredav}{16.7}
\pndef{e10/chance/resnet18c10050}{2.0}
\pndef{e10/hybridhh/adaml2/adaml2-wd0-separatenone/end}{61.1}
\pndef{e10/hybridhh/adaml2/adaml2-wd0-separatenone/endsd}{0.8}
\pndef{e10/hybridhh/adaml2/adaml2-wd0-separatenone/norm}{1.000}
\pndef{e10/hybridhh/adaml2/adaml2-wd0-separatenone/normsd}{0.000}
\pndef{e10/hybridhh/adaml2/adaml2-wd0-separatenone/p2}{96.1}
\pndef{e10/hybridhh/adaml2/adaml2-wd0-separatenone/p2sd}{0.2}
\pndef{e10/hybridhh/adaml2/adaml2-wd0-separatenone/probe}{80.9}
\pndef{e10/hybridhh/adaml2/adaml2-wd0-separatenone/probesd}{1.0}
\pndef{e10/hybridhh/adaml2/adaml2-wd0-separatenone/restored}{61.1}
\pndef{e10/hybridhh/adaml2/adaml2-wd0-separatenone/restoredsd}{0.8}
\pndef{e10/hybridhh/adaml2/adaml2-wd0-separatezeros/end}{61.1}
\pndef{e10/hybridhh/adaml2/adaml2-wd0-separatezeros/endsd}{0.8}
\pndef{e10/hybridhh/adaml2/adaml2-wd0-separatezeros/norm}{1.000}
\pndef{e10/hybridhh/adaml2/adaml2-wd0-separatezeros/normsd}{0.000}
\pndef{e10/hybridhh/adaml2/adaml2-wd0-separatezeros/p2}{96.1}
\pndef{e10/hybridhh/adaml2/adaml2-wd0-separatezeros/p2sd}{0.2}
\pndef{e10/hybridhh/adaml2/adaml2-wd0-separatezeros/probe}{80.9}
\pndef{e10/hybridhh/adaml2/adaml2-wd0-separatezeros/probesd}{1.0}
\pndef{e10/hybridhh/adaml2/adaml2-wd0-separatezeros/restored}{61.1}
\pndef{e10/hybridhh/adaml2/adaml2-wd0-separatezeros/restoredsd}{0.8}
\pndef{e10/hybridhh/adaml2/adaml2-wd0-shared/end}{61.5}
\pndef{e10/hybridhh/adaml2/adaml2-wd0-shared/endsd}{0.6}
\pndef{e10/hybridhh/adaml2/adaml2-wd0-shared/norm}{1.000}
\pndef{e10/hybridhh/adaml2/adaml2-wd0-shared/normsd}{0.000}
\pndef{e10/hybridhh/adaml2/adaml2-wd0-shared/p2}{96.2}
\pndef{e10/hybridhh/adaml2/adaml2-wd0-shared/p2sd}{0.3}
\pndef{e10/hybridhh/adaml2/adaml2-wd0-shared/probe}{80.7}
\pndef{e10/hybridhh/adaml2/adaml2-wd0-shared/probesd}{1.2}
\pndef{e10/hybridhh/adaml2/adaml2-wd0-shared/restored}{61.5}
\pndef{e10/hybridhh/adaml2/adaml2-wd0-shared/restoredsd}{0.6}
\pndef{e10/hybridhh/adaml2/adaml2-wd0.0001-separatenone/end}{61.1}
\pndef{e10/hybridhh/adaml2/adaml2-wd0.0001-separatenone/endsd}{1.2}
\pndef{e10/hybridhh/adaml2/adaml2-wd0.0001-separatenone/norm}{1.000}
\pndef{e10/hybridhh/adaml2/adaml2-wd0.0001-separatenone/normsd}{0.000}
\pndef{e10/hybridhh/adaml2/adaml2-wd0.0001-separatenone/p2}{96.2}
\pndef{e10/hybridhh/adaml2/adaml2-wd0.0001-separatenone/p2sd}{0.2}
\pndef{e10/hybridhh/adaml2/adaml2-wd0.0001-separatenone/probe}{80.5}
\pndef{e10/hybridhh/adaml2/adaml2-wd0.0001-separatenone/probesd}{0.8}
\pndef{e10/hybridhh/adaml2/adaml2-wd0.0001-separatenone/restored}{61.1}
\pndef{e10/hybridhh/adaml2/adaml2-wd0.0001-separatenone/restoredsd}{1.2}
\pndef{e10/hybridhh/adaml2/adaml2-wd0.0001-separatezeros/end}{32.3}
\pndef{e10/hybridhh/adaml2/adaml2-wd0.0001-separatezeros/endsd}{11.5}
\pndef{e10/hybridhh/adaml2/adaml2-wd0.0001-separatezeros/norm}{0.000}
\pndef{e10/hybridhh/adaml2/adaml2-wd0.0001-separatezeros/normsd}{0.000}
\pndef{e10/hybridhh/adaml2/adaml2-wd0.0001-separatezeros/p2}{96.2}
\pndef{e10/hybridhh/adaml2/adaml2-wd0.0001-separatezeros/p2sd}{0.2}
\pndef{e10/hybridhh/adaml2/adaml2-wd0.0001-separatezeros/probe}{80.5}
\pndef{e10/hybridhh/adaml2/adaml2-wd0.0001-separatezeros/probesd}{0.8}
\pndef{e10/hybridhh/adaml2/adaml2-wd0.0001-separatezeros/restored}{61.1}
\pndef{e10/hybridhh/adaml2/adaml2-wd0.0001-separatezeros/restoredsd}{1.2}
\pndef{e10/hybridhh/adaml2/adaml2-wd0.0001-shared/end}{32.3}
\pndef{e10/hybridhh/adaml2/adaml2-wd0.0001-shared/endsd}{11.5}
\pndef{e10/hybridhh/adaml2/adaml2-wd0.0001-shared/norm}{0.000}
\pndef{e10/hybridhh/adaml2/adaml2-wd0.0001-shared/normsd}{0.000}
\pndef{e10/hybridhh/adaml2/adaml2-wd0.0001-shared/p2}{96.1}
\pndef{e10/hybridhh/adaml2/adaml2-wd0.0001-shared/p2sd}{0.2}
\pndef{e10/hybridhh/adaml2/adaml2-wd0.0001-shared/probe}{80.3}
\pndef{e10/hybridhh/adaml2/adaml2-wd0.0001-shared/probesd}{1.0}
\pndef{e10/hybridhh/adaml2/adaml2-wd0.0001-shared/restored}{61.1}
\pndef{e10/hybridhh/adaml2/adaml2-wd0.0001-shared/restoredsd}{0.5}
\pndef{e10/hybridhh/adaml2/adaml2-wd0.0005-separatenone/end}{60.5}
\pndef{e10/hybridhh/adaml2/adaml2-wd0.0005-separatenone/endsd}{0.9}
\pndef{e10/hybridhh/adaml2/adaml2-wd0.0005-separatenone/norm}{1.000}
\pndef{e10/hybridhh/adaml2/adaml2-wd0.0005-separatenone/normsd}{0.000}
\pndef{e10/hybridhh/adaml2/adaml2-wd0.0005-separatenone/p2}{96.3}
\pndef{e10/hybridhh/adaml2/adaml2-wd0.0005-separatenone/p2sd}{0.2}
\pndef{e10/hybridhh/adaml2/adaml2-wd0.0005-separatenone/probe}{79.8}
\pndef{e10/hybridhh/adaml2/adaml2-wd0.0005-separatenone/probesd}{0.8}
\pndef{e10/hybridhh/adaml2/adaml2-wd0.0005-separatenone/restored}{60.5}
\pndef{e10/hybridhh/adaml2/adaml2-wd0.0005-separatenone/restoredsd}{0.9}
\pndef{e10/hybridhh/adaml2/adaml2-wd0.0005-separatezeros/end}{31.5}
\pndef{e10/hybridhh/adaml2/adaml2-wd0.0005-separatezeros/endsd}{7.6}
\pndef{e10/hybridhh/adaml2/adaml2-wd0.0005-separatezeros/norm}{0.000}
\pndef{e10/hybridhh/adaml2/adaml2-wd0.0005-separatezeros/normsd}{0.000}
\pndef{e10/hybridhh/adaml2/adaml2-wd0.0005-separatezeros/p2}{96.3}
\pndef{e10/hybridhh/adaml2/adaml2-wd0.0005-separatezeros/p2sd}{0.2}
\pndef{e10/hybridhh/adaml2/adaml2-wd0.0005-separatezeros/probe}{79.8}
\pndef{e10/hybridhh/adaml2/adaml2-wd0.0005-separatezeros/probesd}{0.8}
\pndef{e10/hybridhh/adaml2/adaml2-wd0.0005-separatezeros/restored}{60.5}
\pndef{e10/hybridhh/adaml2/adaml2-wd0.0005-separatezeros/restoredsd}{0.9}
\pndef{e10/hybridhh/adaml2/adaml2-wd0.0005-shared/end}{31.7}
\pndef{e10/hybridhh/adaml2/adaml2-wd0.0005-shared/endsd}{7.5}
\pndef{e10/hybridhh/adaml2/adaml2-wd0.0005-shared/norm}{0.000}
\pndef{e10/hybridhh/adaml2/adaml2-wd0.0005-shared/normsd}{0.000}
\pndef{e10/hybridhh/adaml2/adaml2-wd0.0005-shared/p2}{96.2}
\pndef{e10/hybridhh/adaml2/adaml2-wd0.0005-shared/p2sd}{0.2}
\pndef{e10/hybridhh/adaml2/adaml2-wd0.0005-shared/probe}{79.5}
\pndef{e10/hybridhh/adaml2/adaml2-wd0.0005-shared/probesd}{0.5}
\pndef{e10/hybridhh/adaml2/adaml2-wd0.0005-shared/restored}{60.5}
\pndef{e10/hybridhh/adaml2/adaml2-wd0.0005-shared/restoredsd}{0.3}
\pndef{e10/hybridhh/adaml2/adamw-wd0-separatenone/end}{61.1}
\pndef{e10/hybridhh/adaml2/adamw-wd0-separatenone/endsd}{0.8}
\pndef{e10/hybridhh/adaml2/adamw-wd0-separatenone/norm}{1.000}
\pndef{e10/hybridhh/adaml2/adamw-wd0-separatenone/normsd}{0.000}
\pndef{e10/hybridhh/adaml2/adamw-wd0-separatenone/p2}{96.1}
\pndef{e10/hybridhh/adaml2/adamw-wd0-separatenone/p2sd}{0.2}
\pndef{e10/hybridhh/adaml2/adamw-wd0-separatenone/probe}{80.9}
\pndef{e10/hybridhh/adaml2/adamw-wd0-separatenone/probesd}{1.0}
\pndef{e10/hybridhh/adaml2/adamw-wd0-separatenone/restored}{61.1}
\pndef{e10/hybridhh/adaml2/adamw-wd0-separatenone/restoredsd}{0.8}
\pndef{e10/hybridhh/adaml2/adamw-wd0-separatezeros/end}{61.1}
\pndef{e10/hybridhh/adaml2/adamw-wd0-separatezeros/endsd}{0.8}
\pndef{e10/hybridhh/adaml2/adamw-wd0-separatezeros/norm}{1.000}
\pndef{e10/hybridhh/adaml2/adamw-wd0-separatezeros/normsd}{0.000}
\pndef{e10/hybridhh/adaml2/adamw-wd0-separatezeros/p2}{96.1}
\pndef{e10/hybridhh/adaml2/adamw-wd0-separatezeros/p2sd}{0.2}
\pndef{e10/hybridhh/adaml2/adamw-wd0-separatezeros/probe}{80.9}
\pndef{e10/hybridhh/adaml2/adamw-wd0-separatezeros/probesd}{1.0}
\pndef{e10/hybridhh/adaml2/adamw-wd0-separatezeros/restored}{61.1}
\pndef{e10/hybridhh/adaml2/adamw-wd0-separatezeros/restoredsd}{0.8}
\pndef{e10/hybridhh/adaml2/adamw-wd0-shared/end}{61.5}
\pndef{e10/hybridhh/adaml2/adamw-wd0-shared/endsd}{0.6}
\pndef{e10/hybridhh/adaml2/adamw-wd0-shared/norm}{1.000}
\pndef{e10/hybridhh/adaml2/adamw-wd0-shared/normsd}{0.000}
\pndef{e10/hybridhh/adaml2/adamw-wd0-shared/p2}{96.2}
\pndef{e10/hybridhh/adaml2/adamw-wd0-shared/p2sd}{0.3}
\pndef{e10/hybridhh/adaml2/adamw-wd0-shared/probe}{80.7}
\pndef{e10/hybridhh/adaml2/adamw-wd0-shared/probesd}{1.2}
\pndef{e10/hybridhh/adaml2/adamw-wd0-shared/restored}{61.5}
\pndef{e10/hybridhh/adaml2/adamw-wd0-shared/restoredsd}{0.6}
\pndef{e10/hybridhh/adaml2/adamw-wd0.0001-separatenone/end}{61.4}
\pndef{e10/hybridhh/adaml2/adamw-wd0.0001-separatenone/endsd}{0.9}
\pndef{e10/hybridhh/adaml2/adamw-wd0.0001-separatenone/norm}{1.000}
\pndef{e10/hybridhh/adaml2/adamw-wd0.0001-separatenone/normsd}{0.000}
\pndef{e10/hybridhh/adaml2/adamw-wd0.0001-separatenone/p2}{95.9}
\pndef{e10/hybridhh/adaml2/adamw-wd0.0001-separatenone/p2sd}{0.3}
\pndef{e10/hybridhh/adaml2/adamw-wd0.0001-separatenone/probe}{80.7}
\pndef{e10/hybridhh/adaml2/adamw-wd0.0001-separatenone/probesd}{0.8}
\pndef{e10/hybridhh/adaml2/adamw-wd0.0001-separatenone/restored}{61.4}
\pndef{e10/hybridhh/adaml2/adamw-wd0.0001-separatenone/restoredsd}{0.9}
\pndef{e10/hybridhh/adaml2/adamw-wd0.0001-separatezeros/end}{61.4}
\pndef{e10/hybridhh/adaml2/adamw-wd0.0001-separatezeros/endsd}{0.9}
\pndef{e10/hybridhh/adaml2/adamw-wd0.0001-separatezeros/norm}{1.000}
\pndef{e10/hybridhh/adaml2/adamw-wd0.0001-separatezeros/normsd}{0.000}
\pndef{e10/hybridhh/adaml2/adamw-wd0.0001-separatezeros/p2}{95.9}
\pndef{e10/hybridhh/adaml2/adamw-wd0.0001-separatezeros/p2sd}{0.3}
\pndef{e10/hybridhh/adaml2/adamw-wd0.0001-separatezeros/probe}{80.7}
\pndef{e10/hybridhh/adaml2/adamw-wd0.0001-separatezeros/probesd}{0.8}
\pndef{e10/hybridhh/adaml2/adamw-wd0.0001-separatezeros/restored}{61.4}
\pndef{e10/hybridhh/adaml2/adamw-wd0.0001-separatezeros/restoredsd}{0.9}
\pndef{e10/hybridhh/adaml2/adamw-wd0.0001-shared/end}{61.4}
\pndef{e10/hybridhh/adaml2/adamw-wd0.0001-shared/endsd}{1.0}
\pndef{e10/hybridhh/adaml2/adamw-wd0.0001-shared/norm}{1.000}
\pndef{e10/hybridhh/adaml2/adamw-wd0.0001-shared/normsd}{0.000}
\pndef{e10/hybridhh/adaml2/adamw-wd0.0001-shared/p2}{96.0}
\pndef{e10/hybridhh/adaml2/adamw-wd0.0001-shared/p2sd}{0.2}
\pndef{e10/hybridhh/adaml2/adamw-wd0.0001-shared/probe}{80.6}
\pndef{e10/hybridhh/adaml2/adamw-wd0.0001-shared/probesd}{1.1}
\pndef{e10/hybridhh/adaml2/adamw-wd0.0001-shared/restored}{61.4}
\pndef{e10/hybridhh/adaml2/adamw-wd0.0001-shared/restoredsd}{1.0}
\pndef{e10/hybridhh/adaml2/adamw-wd0.0005-separatenone/end}{61.3}
\pndef{e10/hybridhh/adaml2/adamw-wd0.0005-separatenone/endsd}{1.0}
\pndef{e10/hybridhh/adaml2/adamw-wd0.0005-separatenone/norm}{1.000}
\pndef{e10/hybridhh/adaml2/adamw-wd0.0005-separatenone/normsd}{0.000}
\pndef{e10/hybridhh/adaml2/adamw-wd0.0005-separatenone/p2}{96.0}
\pndef{e10/hybridhh/adaml2/adamw-wd0.0005-separatenone/p2sd}{0.2}
\pndef{e10/hybridhh/adaml2/adamw-wd0.0005-separatenone/probe}{80.7}
\pndef{e10/hybridhh/adaml2/adamw-wd0.0005-separatenone/probesd}{0.6}
\pndef{e10/hybridhh/adaml2/adamw-wd0.0005-separatenone/restored}{61.3}
\pndef{e10/hybridhh/adaml2/adamw-wd0.0005-separatenone/restoredsd}{1.0}
\pndef{e10/hybridhh/adaml2/adamw-wd0.0005-separatezeros/end}{61.3}
\pndef{e10/hybridhh/adaml2/adamw-wd0.0005-separatezeros/endsd}{1.0}
\pndef{e10/hybridhh/adaml2/adamw-wd0.0005-separatezeros/norm}{0.999}
\pndef{e10/hybridhh/adaml2/adamw-wd0.0005-separatezeros/normsd}{0.000}
\pndef{e10/hybridhh/adaml2/adamw-wd0.0005-separatezeros/p2}{96.0}
\pndef{e10/hybridhh/adaml2/adamw-wd0.0005-separatezeros/p2sd}{0.2}
\pndef{e10/hybridhh/adaml2/adamw-wd0.0005-separatezeros/probe}{80.7}
\pndef{e10/hybridhh/adaml2/adamw-wd0.0005-separatezeros/probesd}{0.6}
\pndef{e10/hybridhh/adaml2/adamw-wd0.0005-separatezeros/restored}{61.3}
\pndef{e10/hybridhh/adaml2/adamw-wd0.0005-separatezeros/restoredsd}{1.0}
\pndef{e10/hybridhh/adaml2/adamw-wd0.0005-shared/end}{61.2}
\pndef{e10/hybridhh/adaml2/adamw-wd0.0005-shared/endsd}{0.6}
\pndef{e10/hybridhh/adaml2/adamw-wd0.0005-shared/norm}{0.999}
\pndef{e10/hybridhh/adaml2/adamw-wd0.0005-shared/normsd}{0.000}
\pndef{e10/hybridhh/adaml2/adamw-wd0.0005-shared/p2}{96.1}
\pndef{e10/hybridhh/adaml2/adamw-wd0.0005-shared/p2sd}{0.2}
\pndef{e10/hybridhh/adaml2/adamw-wd0.0005-shared/probe}{80.7}
\pndef{e10/hybridhh/adaml2/adamw-wd0.0005-shared/probesd}{0.8}
\pndef{e10/hybridhh/adaml2/adamw-wd0.0005-shared/restored}{61.2}
\pndef{e10/hybridhh/adaml2/adamw-wd0.0005-shared/restoredsd}{0.6}
\pndef{e10/hybridhh/adaml2/n}{5}
\pndef{e10/hybridhh/adaml2/p1acc}{92.0}
\pndef{e10/hybridhh/adaml2/p1accsd}{0.4}
\pndef{e10/hybridhh/adaml2/sgd-wd0-separatenone/end}{61.6}
\pndef{e10/hybridhh/adaml2/sgd-wd0-separatenone/endsd}{0.7}
\pndef{e10/hybridhh/adaml2/sgd-wd0-separatenone/norm}{1.000}
\pndef{e10/hybridhh/adaml2/sgd-wd0-separatenone/normsd}{0.000}
\pndef{e10/hybridhh/adaml2/sgd-wd0-separatenone/p2}{95.6}
\pndef{e10/hybridhh/adaml2/sgd-wd0-separatenone/p2sd}{0.2}
\pndef{e10/hybridhh/adaml2/sgd-wd0-separatenone/probe}{80.3}
\pndef{e10/hybridhh/adaml2/sgd-wd0-separatenone/probesd}{0.5}
\pndef{e10/hybridhh/adaml2/sgd-wd0-separatenone/restored}{61.6}
\pndef{e10/hybridhh/adaml2/sgd-wd0-separatenone/restoredsd}{0.7}
\pndef{e10/hybridhh/adaml2/sgd-wd0-separatezeros/end}{61.6}
\pndef{e10/hybridhh/adaml2/sgd-wd0-separatezeros/endsd}{0.7}
\pndef{e10/hybridhh/adaml2/sgd-wd0-separatezeros/norm}{1.000}
\pndef{e10/hybridhh/adaml2/sgd-wd0-separatezeros/normsd}{0.000}
\pndef{e10/hybridhh/adaml2/sgd-wd0-separatezeros/p2}{95.6}
\pndef{e10/hybridhh/adaml2/sgd-wd0-separatezeros/p2sd}{0.2}
\pndef{e10/hybridhh/adaml2/sgd-wd0-separatezeros/probe}{80.3}
\pndef{e10/hybridhh/adaml2/sgd-wd0-separatezeros/probesd}{0.5}
\pndef{e10/hybridhh/adaml2/sgd-wd0-separatezeros/restored}{61.6}
\pndef{e10/hybridhh/adaml2/sgd-wd0-separatezeros/restoredsd}{0.7}
\pndef{e10/hybridhh/adaml2/sgd-wd0-shared/end}{61.8}
\pndef{e10/hybridhh/adaml2/sgd-wd0-shared/endsd}{0.8}
\pndef{e10/hybridhh/adaml2/sgd-wd0-shared/norm}{1.000}
\pndef{e10/hybridhh/adaml2/sgd-wd0-shared/normsd}{0.000}
\pndef{e10/hybridhh/adaml2/sgd-wd0-shared/p2}{95.7}
\pndef{e10/hybridhh/adaml2/sgd-wd0-shared/p2sd}{0.2}
\pndef{e10/hybridhh/adaml2/sgd-wd0-shared/probe}{79.7}
\pndef{e10/hybridhh/adaml2/sgd-wd0-shared/probesd}{0.5}
\pndef{e10/hybridhh/adaml2/sgd-wd0-shared/restored}{61.8}
\pndef{e10/hybridhh/adaml2/sgd-wd0-shared/restoredsd}{0.8}
\pndef{e10/hybridhh/adaml2/sgd-wd0.0001-separatenone/end}{61.8}
\pndef{e10/hybridhh/adaml2/sgd-wd0.0001-separatenone/endsd}{0.6}
\pndef{e10/hybridhh/adaml2/sgd-wd0.0001-separatenone/norm}{1.000}
\pndef{e10/hybridhh/adaml2/sgd-wd0.0001-separatenone/normsd}{0.000}
\pndef{e10/hybridhh/adaml2/sgd-wd0.0001-separatenone/p2}{95.7}
\pndef{e10/hybridhh/adaml2/sgd-wd0.0001-separatenone/p2sd}{0.2}
\pndef{e10/hybridhh/adaml2/sgd-wd0.0001-separatenone/probe}{80.0}
\pndef{e10/hybridhh/adaml2/sgd-wd0.0001-separatenone/probesd}{0.4}
\pndef{e10/hybridhh/adaml2/sgd-wd0.0001-separatenone/restored}{61.8}
\pndef{e10/hybridhh/adaml2/sgd-wd0.0001-separatenone/restoredsd}{0.6}
\pndef{e10/hybridhh/adaml2/sgd-wd0.0001-separatezeros/end}{61.8}
\pndef{e10/hybridhh/adaml2/sgd-wd0.0001-separatezeros/endsd}{0.6}
\pndef{e10/hybridhh/adaml2/sgd-wd0.0001-separatezeros/norm}{0.903}
\pndef{e10/hybridhh/adaml2/sgd-wd0.0001-separatezeros/normsd}{0.000}
\pndef{e10/hybridhh/adaml2/sgd-wd0.0001-separatezeros/p2}{95.7}
\pndef{e10/hybridhh/adaml2/sgd-wd0.0001-separatezeros/p2sd}{0.2}
\pndef{e10/hybridhh/adaml2/sgd-wd0.0001-separatezeros/probe}{80.0}
\pndef{e10/hybridhh/adaml2/sgd-wd0.0001-separatezeros/probesd}{0.4}
\pndef{e10/hybridhh/adaml2/sgd-wd0.0001-separatezeros/restored}{61.8}
\pndef{e10/hybridhh/adaml2/sgd-wd0.0001-separatezeros/restoredsd}{0.6}
\pndef{e10/hybridhh/adaml2/sgd-wd0.0001-shared/end}{61.7}
\pndef{e10/hybridhh/adaml2/sgd-wd0.0001-shared/endsd}{0.4}
\pndef{e10/hybridhh/adaml2/sgd-wd0.0001-shared/norm}{0.903}
\pndef{e10/hybridhh/adaml2/sgd-wd0.0001-shared/normsd}{0.000}
\pndef{e10/hybridhh/adaml2/sgd-wd0.0001-shared/p2}{95.7}
\pndef{e10/hybridhh/adaml2/sgd-wd0.0001-shared/p2sd}{0.3}
\pndef{e10/hybridhh/adaml2/sgd-wd0.0001-shared/probe}{80.0}
\pndef{e10/hybridhh/adaml2/sgd-wd0.0001-shared/probesd}{0.7}
\pndef{e10/hybridhh/adaml2/sgd-wd0.0001-shared/restored}{61.7}
\pndef{e10/hybridhh/adaml2/sgd-wd0.0001-shared/restoredsd}{0.4}
\pndef{e10/hybridhh/adaml2/sgd-wd0.0005-separatenone/end}{61.2}
\pndef{e10/hybridhh/adaml2/sgd-wd0.0005-separatenone/endsd}{1.0}
\pndef{e10/hybridhh/adaml2/sgd-wd0.0005-separatenone/norm}{1.000}
\pndef{e10/hybridhh/adaml2/sgd-wd0.0005-separatenone/normsd}{0.000}
\pndef{e10/hybridhh/adaml2/sgd-wd0.0005-separatenone/p2}{95.9}
\pndef{e10/hybridhh/adaml2/sgd-wd0.0005-separatenone/p2sd}{0.1}
\pndef{e10/hybridhh/adaml2/sgd-wd0.0005-separatenone/probe}{79.8}
\pndef{e10/hybridhh/adaml2/sgd-wd0.0005-separatenone/probesd}{0.4}
\pndef{e10/hybridhh/adaml2/sgd-wd0.0005-separatenone/restored}{61.2}
\pndef{e10/hybridhh/adaml2/sgd-wd0.0005-separatenone/restoredsd}{1.0}
\pndef{e10/hybridhh/adaml2/sgd-wd0.0005-separatezeros/end}{61.2}
\pndef{e10/hybridhh/adaml2/sgd-wd0.0005-separatezeros/endsd}{1.0}
\pndef{e10/hybridhh/adaml2/sgd-wd0.0005-separatezeros/norm}{0.600}
\pndef{e10/hybridhh/adaml2/sgd-wd0.0005-separatezeros/normsd}{0.000}
\pndef{e10/hybridhh/adaml2/sgd-wd0.0005-separatezeros/p2}{95.9}
\pndef{e10/hybridhh/adaml2/sgd-wd0.0005-separatezeros/p2sd}{0.1}
\pndef{e10/hybridhh/adaml2/sgd-wd0.0005-separatezeros/probe}{79.8}
\pndef{e10/hybridhh/adaml2/sgd-wd0.0005-separatezeros/probesd}{0.4}
\pndef{e10/hybridhh/adaml2/sgd-wd0.0005-separatezeros/restored}{61.2}
\pndef{e10/hybridhh/adaml2/sgd-wd0.0005-separatezeros/restoredsd}{1.0}
\pndef{e10/hybridhh/adaml2/sgd-wd0.0005-shared/end}{60.3}
\pndef{e10/hybridhh/adaml2/sgd-wd0.0005-shared/endsd}{0.8}
\pndef{e10/hybridhh/adaml2/sgd-wd0.0005-shared/norm}{0.600}
\pndef{e10/hybridhh/adaml2/sgd-wd0.0005-shared/normsd}{0.000}
\pndef{e10/hybridhh/adaml2/sgd-wd0.0005-shared/p2}{95.9}
\pndef{e10/hybridhh/adaml2/sgd-wd0.0005-shared/p2sd}{0.1}
\pndef{e10/hybridhh/adaml2/sgd-wd0.0005-shared/probe}{79.4}
\pndef{e10/hybridhh/adaml2/sgd-wd0.0005-shared/probesd}{0.7}
\pndef{e10/hybridhh/adaml2/sgd-wd0.0005-shared/restored}{60.3}
\pndef{e10/hybridhh/adaml2/sgd-wd0.0005-shared/restoredsd}{0.8}
\pndef{e10/layeredav/adaml2/adaml2-wd0-separatenone/end}{33.5}
\pndef{e10/layeredav/adaml2/adaml2-wd0-separatenone/endsd}{4.6}
\pndef{e10/layeredav/adaml2/adaml2-wd0-separatenone/norm}{1.000}
\pndef{e10/layeredav/adaml2/adaml2-wd0-separatenone/normsd}{0.000}
\pndef{e10/layeredav/adaml2/adaml2-wd0-separatenone/p2}{92.8}
\pndef{e10/layeredav/adaml2/adaml2-wd0-separatenone/p2sd}{0.1}
\pndef{e10/layeredav/adaml2/adaml2-wd0-separatenone/probe}{66.9}
\pndef{e10/layeredav/adaml2/adaml2-wd0-separatenone/probesd}{0.9}
\pndef{e10/layeredav/adaml2/adaml2-wd0-separatenone/restored}{33.5}
\pndef{e10/layeredav/adaml2/adaml2-wd0-separatenone/restoredsd}{4.6}
\pndef{e10/layeredav/adaml2/adaml2-wd0-separatezeros/end}{33.5}
\pndef{e10/layeredav/adaml2/adaml2-wd0-separatezeros/endsd}{4.6}
\pndef{e10/layeredav/adaml2/adaml2-wd0-separatezeros/norm}{1.000}
\pndef{e10/layeredav/adaml2/adaml2-wd0-separatezeros/normsd}{0.000}
\pndef{e10/layeredav/adaml2/adaml2-wd0-separatezeros/p2}{92.8}
\pndef{e10/layeredav/adaml2/adaml2-wd0-separatezeros/p2sd}{0.1}
\pndef{e10/layeredav/adaml2/adaml2-wd0-separatezeros/probe}{66.9}
\pndef{e10/layeredav/adaml2/adaml2-wd0-separatezeros/probesd}{0.9}
\pndef{e10/layeredav/adaml2/adaml2-wd0-separatezeros/restored}{33.5}
\pndef{e10/layeredav/adaml2/adaml2-wd0-separatezeros/restoredsd}{4.6}
\pndef{e10/layeredav/adaml2/adaml2-wd0-shared/end}{33.6}
\pndef{e10/layeredav/adaml2/adaml2-wd0-shared/endsd}{4.6}
\pndef{e10/layeredav/adaml2/adaml2-wd0-shared/norm}{1.000}
\pndef{e10/layeredav/adaml2/adaml2-wd0-shared/normsd}{0.000}
\pndef{e10/layeredav/adaml2/adaml2-wd0-shared/p2}{92.9}
\pndef{e10/layeredav/adaml2/adaml2-wd0-shared/p2sd}{0.1}
\pndef{e10/layeredav/adaml2/adaml2-wd0-shared/probe}{67.1}
\pndef{e10/layeredav/adaml2/adaml2-wd0-shared/probesd}{0.8}
\pndef{e10/layeredav/adaml2/adaml2-wd0-shared/restored}{33.6}
\pndef{e10/layeredav/adaml2/adaml2-wd0-shared/restoredsd}{4.6}
\pndef{e10/layeredav/adaml2/adaml2-wd0.0001-separatenone/end}{31.9}
\pndef{e10/layeredav/adaml2/adaml2-wd0.0001-separatenone/endsd}{3.9}
\pndef{e10/layeredav/adaml2/adaml2-wd0.0001-separatenone/norm}{1.000}
\pndef{e10/layeredav/adaml2/adaml2-wd0.0001-separatenone/normsd}{0.000}
\pndef{e10/layeredav/adaml2/adaml2-wd0.0001-separatenone/p2}{93.0}
\pndef{e10/layeredav/adaml2/adaml2-wd0.0001-separatenone/p2sd}{0.2}
\pndef{e10/layeredav/adaml2/adaml2-wd0.0001-separatenone/probe}{66.5}
\pndef{e10/layeredav/adaml2/adaml2-wd0.0001-separatenone/probesd}{1.0}
\pndef{e10/layeredav/adaml2/adaml2-wd0.0001-separatenone/restored}{31.9}
\pndef{e10/layeredav/adaml2/adaml2-wd0.0001-separatenone/restoredsd}{3.9}
\pndef{e10/layeredav/adaml2/adaml2-wd0.0001-separatezeros/end}{17.2}
\pndef{e10/layeredav/adaml2/adaml2-wd0.0001-separatezeros/endsd}{1.0}
\pndef{e10/layeredav/adaml2/adaml2-wd0.0001-separatezeros/norm}{0.000}
\pndef{e10/layeredav/adaml2/adaml2-wd0.0001-separatezeros/normsd}{0.000}
\pndef{e10/layeredav/adaml2/adaml2-wd0.0001-separatezeros/p2}{93.0}
\pndef{e10/layeredav/adaml2/adaml2-wd0.0001-separatezeros/p2sd}{0.2}
\pndef{e10/layeredav/adaml2/adaml2-wd0.0001-separatezeros/probe}{66.5}
\pndef{e10/layeredav/adaml2/adaml2-wd0.0001-separatezeros/probesd}{1.0}
\pndef{e10/layeredav/adaml2/adaml2-wd0.0001-separatezeros/restored}{31.9}
\pndef{e10/layeredav/adaml2/adaml2-wd0.0001-separatezeros/restoredsd}{3.9}
\pndef{e10/layeredav/adaml2/adaml2-wd0.0001-shared/end}{17.1}
\pndef{e10/layeredav/adaml2/adaml2-wd0.0001-shared/endsd}{1.0}
\pndef{e10/layeredav/adaml2/adaml2-wd0.0001-shared/norm}{0.000}
\pndef{e10/layeredav/adaml2/adaml2-wd0.0001-shared/normsd}{0.000}
\pndef{e10/layeredav/adaml2/adaml2-wd0.0001-shared/p2}{93.0}
\pndef{e10/layeredav/adaml2/adaml2-wd0.0001-shared/p2sd}{0.2}
\pndef{e10/layeredav/adaml2/adaml2-wd0.0001-shared/probe}{66.6}
\pndef{e10/layeredav/adaml2/adaml2-wd0.0001-shared/probesd}{1.2}
\pndef{e10/layeredav/adaml2/adaml2-wd0.0001-shared/restored}{31.8}
\pndef{e10/layeredav/adaml2/adaml2-wd0.0001-shared/restoredsd}{4.4}
\pndef{e10/layeredav/adaml2/adaml2-wd0.0005-separatenone/end}{28.1}
\pndef{e10/layeredav/adaml2/adaml2-wd0.0005-separatenone/endsd}{4.0}
\pndef{e10/layeredav/adaml2/adaml2-wd0.0005-separatenone/norm}{1.000}
\pndef{e10/layeredav/adaml2/adaml2-wd0.0005-separatenone/normsd}{0.000}
\pndef{e10/layeredav/adaml2/adaml2-wd0.0005-separatenone/p2}{93.2}
\pndef{e10/layeredav/adaml2/adaml2-wd0.0005-separatenone/p2sd}{0.4}
\pndef{e10/layeredav/adaml2/adaml2-wd0.0005-separatenone/probe}{63.9}
\pndef{e10/layeredav/adaml2/adaml2-wd0.0005-separatenone/probesd}{0.8}
\pndef{e10/layeredav/adaml2/adaml2-wd0.0005-separatenone/restored}{28.1}
\pndef{e10/layeredav/adaml2/adaml2-wd0.0005-separatenone/restoredsd}{4.0}
\pndef{e10/layeredav/adaml2/adaml2-wd0.0005-separatezeros/end}{17.2}
\pndef{e10/layeredav/adaml2/adaml2-wd0.0005-separatezeros/endsd}{1.0}
\pndef{e10/layeredav/adaml2/adaml2-wd0.0005-separatezeros/norm}{0.000}
\pndef{e10/layeredav/adaml2/adaml2-wd0.0005-separatezeros/normsd}{0.000}
\pndef{e10/layeredav/adaml2/adaml2-wd0.0005-separatezeros/p2}{93.2}
\pndef{e10/layeredav/adaml2/adaml2-wd0.0005-separatezeros/p2sd}{0.4}
\pndef{e10/layeredav/adaml2/adaml2-wd0.0005-separatezeros/probe}{63.9}
\pndef{e10/layeredav/adaml2/adaml2-wd0.0005-separatezeros/probesd}{0.8}
\pndef{e10/layeredav/adaml2/adaml2-wd0.0005-separatezeros/restored}{28.1}
\pndef{e10/layeredav/adaml2/adaml2-wd0.0005-separatezeros/restoredsd}{4.0}
\pndef{e10/layeredav/adaml2/adaml2-wd0.0005-shared/end}{17.1}
\pndef{e10/layeredav/adaml2/adaml2-wd0.0005-shared/endsd}{1.0}
\pndef{e10/layeredav/adaml2/adaml2-wd0.0005-shared/norm}{0.000}
\pndef{e10/layeredav/adaml2/adaml2-wd0.0005-shared/normsd}{0.000}
\pndef{e10/layeredav/adaml2/adaml2-wd0.0005-shared/p2}{93.1}
\pndef{e10/layeredav/adaml2/adaml2-wd0.0005-shared/p2sd}{0.3}
\pndef{e10/layeredav/adaml2/adaml2-wd0.0005-shared/probe}{64.2}
\pndef{e10/layeredav/adaml2/adaml2-wd0.0005-shared/probesd}{0.6}
\pndef{e10/layeredav/adaml2/adaml2-wd0.0005-shared/restored}{28.1}
\pndef{e10/layeredav/adaml2/adaml2-wd0.0005-shared/restoredsd}{3.9}
\pndef{e10/layeredav/adaml2/adamw-wd0-separatenone/end}{33.5}
\pndef{e10/layeredav/adaml2/adamw-wd0-separatenone/endsd}{4.6}
\pndef{e10/layeredav/adaml2/adamw-wd0-separatenone/norm}{1.000}
\pndef{e10/layeredav/adaml2/adamw-wd0-separatenone/normsd}{0.000}
\pndef{e10/layeredav/adaml2/adamw-wd0-separatenone/p2}{92.8}
\pndef{e10/layeredav/adaml2/adamw-wd0-separatenone/p2sd}{0.1}
\pndef{e10/layeredav/adaml2/adamw-wd0-separatenone/probe}{66.9}
\pndef{e10/layeredav/adaml2/adamw-wd0-separatenone/probesd}{0.9}
\pndef{e10/layeredav/adaml2/adamw-wd0-separatenone/restored}{33.5}
\pndef{e10/layeredav/adaml2/adamw-wd0-separatenone/restoredsd}{4.6}
\pndef{e10/layeredav/adaml2/adamw-wd0-separatezeros/end}{33.5}
\pndef{e10/layeredav/adaml2/adamw-wd0-separatezeros/endsd}{4.6}
\pndef{e10/layeredav/adaml2/adamw-wd0-separatezeros/norm}{1.000}
\pndef{e10/layeredav/adaml2/adamw-wd0-separatezeros/normsd}{0.000}
\pndef{e10/layeredav/adaml2/adamw-wd0-separatezeros/p2}{92.8}
\pndef{e10/layeredav/adaml2/adamw-wd0-separatezeros/p2sd}{0.1}
\pndef{e10/layeredav/adaml2/adamw-wd0-separatezeros/probe}{66.9}
\pndef{e10/layeredav/adaml2/adamw-wd0-separatezeros/probesd}{0.9}
\pndef{e10/layeredav/adaml2/adamw-wd0-separatezeros/restored}{33.5}
\pndef{e10/layeredav/adaml2/adamw-wd0-separatezeros/restoredsd}{4.6}
\pndef{e10/layeredav/adaml2/adamw-wd0-shared/end}{33.6}
\pndef{e10/layeredav/adaml2/adamw-wd0-shared/endsd}{4.6}
\pndef{e10/layeredav/adaml2/adamw-wd0-shared/norm}{1.000}
\pndef{e10/layeredav/adaml2/adamw-wd0-shared/normsd}{0.000}
\pndef{e10/layeredav/adaml2/adamw-wd0-shared/p2}{92.9}
\pndef{e10/layeredav/adaml2/adamw-wd0-shared/p2sd}{0.1}
\pndef{e10/layeredav/adaml2/adamw-wd0-shared/probe}{67.1}
\pndef{e10/layeredav/adaml2/adamw-wd0-shared/probesd}{0.8}
\pndef{e10/layeredav/adaml2/adamw-wd0-shared/restored}{33.6}
\pndef{e10/layeredav/adaml2/adamw-wd0-shared/restoredsd}{4.6}
\pndef{e10/layeredav/adaml2/adamw-wd0.0001-separatenone/end}{33.6}
\pndef{e10/layeredav/adaml2/adamw-wd0.0001-separatenone/endsd}{4.1}
\pndef{e10/layeredav/adaml2/adamw-wd0.0001-separatenone/norm}{1.000}
\pndef{e10/layeredav/adaml2/adamw-wd0.0001-separatenone/normsd}{0.000}
\pndef{e10/layeredav/adaml2/adamw-wd0.0001-separatenone/p2}{92.8}
\pndef{e10/layeredav/adaml2/adamw-wd0.0001-separatenone/p2sd}{0.2}
\pndef{e10/layeredav/adaml2/adamw-wd0.0001-separatenone/probe}{66.8}
\pndef{e10/layeredav/adaml2/adamw-wd0.0001-separatenone/probesd}{1.0}
\pndef{e10/layeredav/adaml2/adamw-wd0.0001-separatenone/restored}{33.6}
\pndef{e10/layeredav/adaml2/adamw-wd0.0001-separatenone/restoredsd}{4.1}
\pndef{e10/layeredav/adaml2/adamw-wd0.0001-separatezeros/end}{33.6}
\pndef{e10/layeredav/adaml2/adamw-wd0.0001-separatezeros/endsd}{4.1}
\pndef{e10/layeredav/adaml2/adamw-wd0.0001-separatezeros/norm}{1.000}
\pndef{e10/layeredav/adaml2/adamw-wd0.0001-separatezeros/normsd}{0.000}
\pndef{e10/layeredav/adaml2/adamw-wd0.0001-separatezeros/p2}{92.8}
\pndef{e10/layeredav/adaml2/adamw-wd0.0001-separatezeros/p2sd}{0.2}
\pndef{e10/layeredav/adaml2/adamw-wd0.0001-separatezeros/probe}{66.8}
\pndef{e10/layeredav/adaml2/adamw-wd0.0001-separatezeros/probesd}{1.0}
\pndef{e10/layeredav/adaml2/adamw-wd0.0001-separatezeros/restored}{33.6}
\pndef{e10/layeredav/adaml2/adamw-wd0.0001-separatezeros/restoredsd}{4.1}
\pndef{e10/layeredav/adaml2/adamw-wd0.0001-shared/end}{33.8}
\pndef{e10/layeredav/adaml2/adamw-wd0.0001-shared/endsd}{4.5}
\pndef{e10/layeredav/adaml2/adamw-wd0.0001-shared/norm}{1.000}
\pndef{e10/layeredav/adaml2/adamw-wd0.0001-shared/normsd}{0.000}
\pndef{e10/layeredav/adaml2/adamw-wd0.0001-shared/p2}{92.9}
\pndef{e10/layeredav/adaml2/adamw-wd0.0001-shared/p2sd}{0.1}
\pndef{e10/layeredav/adaml2/adamw-wd0.0001-shared/probe}{66.7}
\pndef{e10/layeredav/adaml2/adamw-wd0.0001-shared/probesd}{0.8}
\pndef{e10/layeredav/adaml2/adamw-wd0.0001-shared/restored}{33.8}
\pndef{e10/layeredav/adaml2/adamw-wd0.0001-shared/restoredsd}{4.5}
\pndef{e10/layeredav/adaml2/adamw-wd0.0005-separatenone/end}{33.7}
\pndef{e10/layeredav/adaml2/adamw-wd0.0005-separatenone/endsd}{4.4}
\pndef{e10/layeredav/adaml2/adamw-wd0.0005-separatenone/norm}{1.000}
\pndef{e10/layeredav/adaml2/adamw-wd0.0005-separatenone/normsd}{0.000}
\pndef{e10/layeredav/adaml2/adamw-wd0.0005-separatenone/p2}{93.0}
\pndef{e10/layeredav/adaml2/adamw-wd0.0005-separatenone/p2sd}{0.1}
\pndef{e10/layeredav/adaml2/adamw-wd0.0005-separatenone/probe}{66.9}
\pndef{e10/layeredav/adaml2/adamw-wd0.0005-separatenone/probesd}{1.0}
\pndef{e10/layeredav/adaml2/adamw-wd0.0005-separatenone/restored}{33.7}
\pndef{e10/layeredav/adaml2/adamw-wd0.0005-separatenone/restoredsd}{4.4}
\pndef{e10/layeredav/adaml2/adamw-wd0.0005-separatezeros/end}{33.7}
\pndef{e10/layeredav/adaml2/adamw-wd0.0005-separatezeros/endsd}{4.4}
\pndef{e10/layeredav/adaml2/adamw-wd0.0005-separatezeros/norm}{0.999}
\pndef{e10/layeredav/adaml2/adamw-wd0.0005-separatezeros/normsd}{0.000}
\pndef{e10/layeredav/adaml2/adamw-wd0.0005-separatezeros/p2}{93.0}
\pndef{e10/layeredav/adaml2/adamw-wd0.0005-separatezeros/p2sd}{0.1}
\pndef{e10/layeredav/adaml2/adamw-wd0.0005-separatezeros/probe}{66.9}
\pndef{e10/layeredav/adaml2/adamw-wd0.0005-separatezeros/probesd}{1.0}
\pndef{e10/layeredav/adaml2/adamw-wd0.0005-separatezeros/restored}{33.7}
\pndef{e10/layeredav/adaml2/adamw-wd0.0005-separatezeros/restoredsd}{4.4}
\pndef{e10/layeredav/adaml2/adamw-wd0.0005-shared/end}{33.6}
\pndef{e10/layeredav/adaml2/adamw-wd0.0005-shared/endsd}{4.4}
\pndef{e10/layeredav/adaml2/adamw-wd0.0005-shared/norm}{0.999}
\pndef{e10/layeredav/adaml2/adamw-wd0.0005-shared/normsd}{0.000}
\pndef{e10/layeredav/adaml2/adamw-wd0.0005-shared/p2}{92.8}
\pndef{e10/layeredav/adaml2/adamw-wd0.0005-shared/p2sd}{0.3}
\pndef{e10/layeredav/adaml2/adamw-wd0.0005-shared/probe}{67.1}
\pndef{e10/layeredav/adaml2/adamw-wd0.0005-shared/probesd}{0.6}
\pndef{e10/layeredav/adaml2/adamw-wd0.0005-shared/restored}{33.6}
\pndef{e10/layeredav/adaml2/adamw-wd0.0005-shared/restoredsd}{4.4}
\pndef{e10/layeredav/adaml2/n}{5}
\pndef{e10/layeredav/adaml2/p1acc}{82.3}
\pndef{e10/layeredav/adaml2/p1accsd}{0.4}
\pndef{e10/layeredav/adaml2/sgd-wd0-separatenone/end}{36.2}
\pndef{e10/layeredav/adaml2/sgd-wd0-separatenone/endsd}{1.8}
\pndef{e10/layeredav/adaml2/sgd-wd0-separatenone/norm}{1.000}
\pndef{e10/layeredav/adaml2/sgd-wd0-separatenone/normsd}{0.000}
\pndef{e10/layeredav/adaml2/sgd-wd0-separatenone/p2}{93.2}
\pndef{e10/layeredav/adaml2/sgd-wd0-separatenone/p2sd}{0.2}
\pndef{e10/layeredav/adaml2/sgd-wd0-separatenone/probe}{65.1}
\pndef{e10/layeredav/adaml2/sgd-wd0-separatenone/probesd}{0.6}
\pndef{e10/layeredav/adaml2/sgd-wd0-separatenone/restored}{36.2}
\pndef{e10/layeredav/adaml2/sgd-wd0-separatenone/restoredsd}{1.8}
\pndef{e10/layeredav/adaml2/sgd-wd0-separatezeros/end}{36.2}
\pndef{e10/layeredav/adaml2/sgd-wd0-separatezeros/endsd}{1.8}
\pndef{e10/layeredav/adaml2/sgd-wd0-separatezeros/norm}{1.000}
\pndef{e10/layeredav/adaml2/sgd-wd0-separatezeros/normsd}{0.000}
\pndef{e10/layeredav/adaml2/sgd-wd0-separatezeros/p2}{93.2}
\pndef{e10/layeredav/adaml2/sgd-wd0-separatezeros/p2sd}{0.2}
\pndef{e10/layeredav/adaml2/sgd-wd0-separatezeros/probe}{65.1}
\pndef{e10/layeredav/adaml2/sgd-wd0-separatezeros/probesd}{0.6}
\pndef{e10/layeredav/adaml2/sgd-wd0-separatezeros/restored}{36.2}
\pndef{e10/layeredav/adaml2/sgd-wd0-separatezeros/restoredsd}{1.8}
\pndef{e10/layeredav/adaml2/sgd-wd0-shared/end}{36.9}
\pndef{e10/layeredav/adaml2/sgd-wd0-shared/endsd}{0.6}
\pndef{e10/layeredav/adaml2/sgd-wd0-shared/norm}{1.000}
\pndef{e10/layeredav/adaml2/sgd-wd0-shared/normsd}{0.000}
\pndef{e10/layeredav/adaml2/sgd-wd0-shared/p2}{93.2}
\pndef{e10/layeredav/adaml2/sgd-wd0-shared/p2sd}{0.2}
\pndef{e10/layeredav/adaml2/sgd-wd0-shared/probe}{65.1}
\pndef{e10/layeredav/adaml2/sgd-wd0-shared/probesd}{0.8}
\pndef{e10/layeredav/adaml2/sgd-wd0-shared/restored}{36.9}
\pndef{e10/layeredav/adaml2/sgd-wd0-shared/restoredsd}{0.6}
\pndef{e10/layeredav/adaml2/sgd-wd0.0001-separatenone/end}{36.6}
\pndef{e10/layeredav/adaml2/sgd-wd0.0001-separatenone/endsd}{2.6}
\pndef{e10/layeredav/adaml2/sgd-wd0.0001-separatenone/norm}{1.000}
\pndef{e10/layeredav/adaml2/sgd-wd0.0001-separatenone/normsd}{0.000}
\pndef{e10/layeredav/adaml2/sgd-wd0.0001-separatenone/p2}{93.1}
\pndef{e10/layeredav/adaml2/sgd-wd0.0001-separatenone/p2sd}{0.2}
\pndef{e10/layeredav/adaml2/sgd-wd0.0001-separatenone/probe}{65.1}
\pndef{e10/layeredav/adaml2/sgd-wd0.0001-separatenone/probesd}{1.1}
\pndef{e10/layeredav/adaml2/sgd-wd0.0001-separatenone/restored}{36.6}
\pndef{e10/layeredav/adaml2/sgd-wd0.0001-separatenone/restoredsd}{2.6}
\pndef{e10/layeredav/adaml2/sgd-wd0.0001-separatezeros/end}{36.6}
\pndef{e10/layeredav/adaml2/sgd-wd0.0001-separatezeros/endsd}{2.6}
\pndef{e10/layeredav/adaml2/sgd-wd0.0001-separatezeros/norm}{0.922}
\pndef{e10/layeredav/adaml2/sgd-wd0.0001-separatezeros/normsd}{0.000}
\pndef{e10/layeredav/adaml2/sgd-wd0.0001-separatezeros/p2}{93.1}
\pndef{e10/layeredav/adaml2/sgd-wd0.0001-separatezeros/p2sd}{0.2}
\pndef{e10/layeredav/adaml2/sgd-wd0.0001-separatezeros/probe}{65.1}
\pndef{e10/layeredav/adaml2/sgd-wd0.0001-separatezeros/probesd}{1.1}
\pndef{e10/layeredav/adaml2/sgd-wd0.0001-separatezeros/restored}{36.6}
\pndef{e10/layeredav/adaml2/sgd-wd0.0001-separatezeros/restoredsd}{2.6}
\pndef{e10/layeredav/adaml2/sgd-wd0.0001-shared/end}{35.3}
\pndef{e10/layeredav/adaml2/sgd-wd0.0001-shared/endsd}{2.5}
\pndef{e10/layeredav/adaml2/sgd-wd0.0001-shared/norm}{0.922}
\pndef{e10/layeredav/adaml2/sgd-wd0.0001-shared/normsd}{0.000}
\pndef{e10/layeredav/adaml2/sgd-wd0.0001-shared/p2}{93.1}
\pndef{e10/layeredav/adaml2/sgd-wd0.0001-shared/p2sd}{0.1}
\pndef{e10/layeredav/adaml2/sgd-wd0.0001-shared/probe}{65.0}
\pndef{e10/layeredav/adaml2/sgd-wd0.0001-shared/probesd}{0.7}
\pndef{e10/layeredav/adaml2/sgd-wd0.0001-shared/restored}{35.3}
\pndef{e10/layeredav/adaml2/sgd-wd0.0001-shared/restoredsd}{2.5}
\pndef{e10/layeredav/adaml2/sgd-wd0.0005-separatenone/end}{34.3}
\pndef{e10/layeredav/adaml2/sgd-wd0.0005-separatenone/endsd}{2.4}
\pndef{e10/layeredav/adaml2/sgd-wd0.0005-separatenone/norm}{1.000}
\pndef{e10/layeredav/adaml2/sgd-wd0.0005-separatenone/normsd}{0.000}
\pndef{e10/layeredav/adaml2/sgd-wd0.0005-separatenone/p2}{93.3}
\pndef{e10/layeredav/adaml2/sgd-wd0.0005-separatenone/p2sd}{0.3}
\pndef{e10/layeredav/adaml2/sgd-wd0.0005-separatenone/probe}{64.0}
\pndef{e10/layeredav/adaml2/sgd-wd0.0005-separatenone/probesd}{0.7}
\pndef{e10/layeredav/adaml2/sgd-wd0.0005-separatenone/restored}{34.3}
\pndef{e10/layeredav/adaml2/sgd-wd0.0005-separatenone/restoredsd}{2.4}
\pndef{e10/layeredav/adaml2/sgd-wd0.0005-separatezeros/end}{34.3}
\pndef{e10/layeredav/adaml2/sgd-wd0.0005-separatezeros/endsd}{2.4}
\pndef{e10/layeredav/adaml2/sgd-wd0.0005-separatezeros/norm}{0.665}
\pndef{e10/layeredav/adaml2/sgd-wd0.0005-separatezeros/normsd}{0.000}
\pndef{e10/layeredav/adaml2/sgd-wd0.0005-separatezeros/p2}{93.3}
\pndef{e10/layeredav/adaml2/sgd-wd0.0005-separatezeros/p2sd}{0.3}
\pndef{e10/layeredav/adaml2/sgd-wd0.0005-separatezeros/probe}{64.0}
\pndef{e10/layeredav/adaml2/sgd-wd0.0005-separatezeros/probesd}{0.7}
\pndef{e10/layeredav/adaml2/sgd-wd0.0005-separatezeros/restored}{34.3}
\pndef{e10/layeredav/adaml2/sgd-wd0.0005-separatezeros/restoredsd}{2.4}
\pndef{e10/layeredav/adaml2/sgd-wd0.0005-shared/end}{34.7}
\pndef{e10/layeredav/adaml2/sgd-wd0.0005-shared/endsd}{1.0}
\pndef{e10/layeredav/adaml2/sgd-wd0.0005-shared/norm}{0.665}
\pndef{e10/layeredav/adaml2/sgd-wd0.0005-shared/normsd}{0.000}
\pndef{e10/layeredav/adaml2/sgd-wd0.0005-shared/p2}{93.4}
\pndef{e10/layeredav/adaml2/sgd-wd0.0005-shared/p2sd}{0.1}
\pndef{e10/layeredav/adaml2/sgd-wd0.0005-shared/probe}{63.9}
\pndef{e10/layeredav/adaml2/sgd-wd0.0005-shared/probesd}{0.4}
\pndef{e10/layeredav/adaml2/sgd-wd0.0005-shared/restored}{34.7}
\pndef{e10/layeredav/adaml2/sgd-wd0.0005-shared/restoredsd}{1.0}
\pndef{e10/resnet18c10050/sgd/adaml2-wd0-separatenone/end}{20.5}
\pndef{e10/resnet18c10050/sgd/adaml2-wd0-separatenone/endsd}{0.7}
\pndef{e10/resnet18c10050/sgd/adaml2-wd0-separatenone/norm}{1.000}
\pndef{e10/resnet18c10050/sgd/adaml2-wd0-separatenone/normsd}{0.000}
\pndef{e10/resnet18c10050/sgd/adaml2-wd0-separatenone/p2}{76.5}
\pndef{e10/resnet18c10050/sgd/adaml2-wd0-separatenone/p2sd}{0.5}
\pndef{e10/resnet18c10050/sgd/adaml2-wd0-separatenone/probe}{56.4}
\pndef{e10/resnet18c10050/sgd/adaml2-wd0-separatenone/probesd}{0.4}
\pndef{e10/resnet18c10050/sgd/adaml2-wd0-separatenone/restored}{20.5}
\pndef{e10/resnet18c10050/sgd/adaml2-wd0-separatenone/restoredsd}{0.7}
\pndef{e10/resnet18c10050/sgd/adaml2-wd0-separatezeros/end}{20.4}
\pndef{e10/resnet18c10050/sgd/adaml2-wd0-separatezeros/endsd}{0.8}
\pndef{e10/resnet18c10050/sgd/adaml2-wd0-separatezeros/norm}{1.000}
\pndef{e10/resnet18c10050/sgd/adaml2-wd0-separatezeros/normsd}{0.000}
\pndef{e10/resnet18c10050/sgd/adaml2-wd0-separatezeros/p2}{76.4}
\pndef{e10/resnet18c10050/sgd/adaml2-wd0-separatezeros/p2sd}{0.6}
\pndef{e10/resnet18c10050/sgd/adaml2-wd0-separatezeros/probe}{56.3}
\pndef{e10/resnet18c10050/sgd/adaml2-wd0-separatezeros/probesd}{0.4}
\pndef{e10/resnet18c10050/sgd/adaml2-wd0-separatezeros/restored}{20.4}
\pndef{e10/resnet18c10050/sgd/adaml2-wd0-separatezeros/restoredsd}{0.8}
\pndef{e10/resnet18c10050/sgd/adaml2-wd0-shared/end}{20.5}
\pndef{e10/resnet18c10050/sgd/adaml2-wd0-shared/endsd}{0.5}
\pndef{e10/resnet18c10050/sgd/adaml2-wd0-shared/norm}{1.000}
\pndef{e10/resnet18c10050/sgd/adaml2-wd0-shared/normsd}{0.000}
\pndef{e10/resnet18c10050/sgd/adaml2-wd0-shared/p2}{76.5}
\pndef{e10/resnet18c10050/sgd/adaml2-wd0-shared/p2sd}{0.6}
\pndef{e10/resnet18c10050/sgd/adaml2-wd0-shared/probe}{56.4}
\pndef{e10/resnet18c10050/sgd/adaml2-wd0-shared/probesd}{0.4}
\pndef{e10/resnet18c10050/sgd/adaml2-wd0-shared/restored}{20.5}
\pndef{e10/resnet18c10050/sgd/adaml2-wd0-shared/restoredsd}{0.5}
\pndef{e10/resnet18c10050/sgd/adaml2-wd0.0001-separatenone/end}{20.2}
\pndef{e10/resnet18c10050/sgd/adaml2-wd0.0001-separatenone/endsd}{0.9}
\pndef{e10/resnet18c10050/sgd/adaml2-wd0.0001-separatenone/norm}{1.000}
\pndef{e10/resnet18c10050/sgd/adaml2-wd0.0001-separatenone/normsd}{0.000}
\pndef{e10/resnet18c10050/sgd/adaml2-wd0.0001-separatenone/p2}{76.7}
\pndef{e10/resnet18c10050/sgd/adaml2-wd0.0001-separatenone/p2sd}{0.4}
\pndef{e10/resnet18c10050/sgd/adaml2-wd0.0001-separatenone/probe}{54.3}
\pndef{e10/resnet18c10050/sgd/adaml2-wd0.0001-separatenone/probesd}{0.9}
\pndef{e10/resnet18c10050/sgd/adaml2-wd0.0001-separatenone/restored}{20.2}
\pndef{e10/resnet18c10050/sgd/adaml2-wd0.0001-separatenone/restoredsd}{0.9}
\pndef{e10/resnet18c10050/sgd/adaml2-wd0.0001-separatezeros/end}{2.6}
\pndef{e10/resnet18c10050/sgd/adaml2-wd0.0001-separatezeros/endsd}{0.5}
\pndef{e10/resnet18c10050/sgd/adaml2-wd0.0001-separatezeros/norm}{0.000}
\pndef{e10/resnet18c10050/sgd/adaml2-wd0.0001-separatezeros/normsd}{0.000}
\pndef{e10/resnet18c10050/sgd/adaml2-wd0.0001-separatezeros/p2}{76.8}
\pndef{e10/resnet18c10050/sgd/adaml2-wd0.0001-separatezeros/p2sd}{0.6}
\pndef{e10/resnet18c10050/sgd/adaml2-wd0.0001-separatezeros/probe}{54.2}
\pndef{e10/resnet18c10050/sgd/adaml2-wd0.0001-separatezeros/probesd}{0.8}
\pndef{e10/resnet18c10050/sgd/adaml2-wd0.0001-separatezeros/restored}{20.4}
\pndef{e10/resnet18c10050/sgd/adaml2-wd0.0001-separatezeros/restoredsd}{0.6}
\pndef{e10/resnet18c10050/sgd/adaml2-wd0.0001-shared/end}{2.6}
\pndef{e10/resnet18c10050/sgd/adaml2-wd0.0001-shared/endsd}{0.5}
\pndef{e10/resnet18c10050/sgd/adaml2-wd0.0001-shared/norm}{0.000}
\pndef{e10/resnet18c10050/sgd/adaml2-wd0.0001-shared/normsd}{0.000}
\pndef{e10/resnet18c10050/sgd/adaml2-wd0.0001-shared/p2}{77.0}
\pndef{e10/resnet18c10050/sgd/adaml2-wd0.0001-shared/p2sd}{0.5}
\pndef{e10/resnet18c10050/sgd/adaml2-wd0.0001-shared/probe}{53.9}
\pndef{e10/resnet18c10050/sgd/adaml2-wd0.0001-shared/probesd}{0.6}
\pndef{e10/resnet18c10050/sgd/adaml2-wd0.0001-shared/restored}{20.2}
\pndef{e10/resnet18c10050/sgd/adaml2-wd0.0001-shared/restoredsd}{0.7}
\pndef{e10/resnet18c10050/sgd/adaml2-wd0.0005-separatenone/end}{18.4}
\pndef{e10/resnet18c10050/sgd/adaml2-wd0.0005-separatenone/endsd}{1.3}
\pndef{e10/resnet18c10050/sgd/adaml2-wd0.0005-separatenone/norm}{1.000}
\pndef{e10/resnet18c10050/sgd/adaml2-wd0.0005-separatenone/normsd}{0.000}
\pndef{e10/resnet18c10050/sgd/adaml2-wd0.0005-separatenone/p2}{76.0}
\pndef{e10/resnet18c10050/sgd/adaml2-wd0.0005-separatenone/p2sd}{0.4}
\pndef{e10/resnet18c10050/sgd/adaml2-wd0.0005-separatenone/probe}{50.8}
\pndef{e10/resnet18c10050/sgd/adaml2-wd0.0005-separatenone/probesd}{0.9}
\pndef{e10/resnet18c10050/sgd/adaml2-wd0.0005-separatenone/restored}{18.4}
\pndef{e10/resnet18c10050/sgd/adaml2-wd0.0005-separatenone/restoredsd}{1.3}
\pndef{e10/resnet18c10050/sgd/adaml2-wd0.0005-separatezeros/end}{2.4}
\pndef{e10/resnet18c10050/sgd/adaml2-wd0.0005-separatezeros/endsd}{0.3}
\pndef{e10/resnet18c10050/sgd/adaml2-wd0.0005-separatezeros/norm}{0.000}
\pndef{e10/resnet18c10050/sgd/adaml2-wd0.0005-separatezeros/normsd}{0.000}
\pndef{e10/resnet18c10050/sgd/adaml2-wd0.0005-separatezeros/p2}{75.9}
\pndef{e10/resnet18c10050/sgd/adaml2-wd0.0005-separatezeros/p2sd}{0.7}
\pndef{e10/resnet18c10050/sgd/adaml2-wd0.0005-separatezeros/probe}{51.1}
\pndef{e10/resnet18c10050/sgd/adaml2-wd0.0005-separatezeros/probesd}{0.6}
\pndef{e10/resnet18c10050/sgd/adaml2-wd0.0005-separatezeros/restored}{18.0}
\pndef{e10/resnet18c10050/sgd/adaml2-wd0.0005-separatezeros/restoredsd}{1.2}
\pndef{e10/resnet18c10050/sgd/adaml2-wd0.0005-shared/end}{2.5}
\pndef{e10/resnet18c10050/sgd/adaml2-wd0.0005-shared/endsd}{0.4}
\pndef{e10/resnet18c10050/sgd/adaml2-wd0.0005-shared/norm}{0.000}
\pndef{e10/resnet18c10050/sgd/adaml2-wd0.0005-shared/normsd}{0.000}
\pndef{e10/resnet18c10050/sgd/adaml2-wd0.0005-shared/p2}{76.1}
\pndef{e10/resnet18c10050/sgd/adaml2-wd0.0005-shared/p2sd}{0.4}
\pndef{e10/resnet18c10050/sgd/adaml2-wd0.0005-shared/probe}{50.5}
\pndef{e10/resnet18c10050/sgd/adaml2-wd0.0005-shared/probesd}{0.6}
\pndef{e10/resnet18c10050/sgd/adaml2-wd0.0005-shared/restored}{18.4}
\pndef{e10/resnet18c10050/sgd/adaml2-wd0.0005-shared/restoredsd}{1.4}
\pndef{e10/resnet18c10050/sgd/adamw-wd0-separatenone/end}{20.5}
\pndef{e10/resnet18c10050/sgd/adamw-wd0-separatenone/endsd}{0.7}
\pndef{e10/resnet18c10050/sgd/adamw-wd0-separatenone/norm}{1.000}
\pndef{e10/resnet18c10050/sgd/adamw-wd0-separatenone/normsd}{0.000}
\pndef{e10/resnet18c10050/sgd/adamw-wd0-separatenone/p2}{76.5}
\pndef{e10/resnet18c10050/sgd/adamw-wd0-separatenone/p2sd}{0.5}
\pndef{e10/resnet18c10050/sgd/adamw-wd0-separatenone/probe}{56.4}
\pndef{e10/resnet18c10050/sgd/adamw-wd0-separatenone/probesd}{0.4}
\pndef{e10/resnet18c10050/sgd/adamw-wd0-separatenone/restored}{20.5}
\pndef{e10/resnet18c10050/sgd/adamw-wd0-separatenone/restoredsd}{0.7}
\pndef{e10/resnet18c10050/sgd/adamw-wd0-separatezeros/end}{20.4}
\pndef{e10/resnet18c10050/sgd/adamw-wd0-separatezeros/endsd}{0.8}
\pndef{e10/resnet18c10050/sgd/adamw-wd0-separatezeros/norm}{1.000}
\pndef{e10/resnet18c10050/sgd/adamw-wd0-separatezeros/normsd}{0.000}
\pndef{e10/resnet18c10050/sgd/adamw-wd0-separatezeros/p2}{76.4}
\pndef{e10/resnet18c10050/sgd/adamw-wd0-separatezeros/p2sd}{0.6}
\pndef{e10/resnet18c10050/sgd/adamw-wd0-separatezeros/probe}{56.3}
\pndef{e10/resnet18c10050/sgd/adamw-wd0-separatezeros/probesd}{0.4}
\pndef{e10/resnet18c10050/sgd/adamw-wd0-separatezeros/restored}{20.4}
\pndef{e10/resnet18c10050/sgd/adamw-wd0-separatezeros/restoredsd}{0.8}
\pndef{e10/resnet18c10050/sgd/adamw-wd0-shared/end}{20.5}
\pndef{e10/resnet18c10050/sgd/adamw-wd0-shared/endsd}{0.5}
\pndef{e10/resnet18c10050/sgd/adamw-wd0-shared/norm}{1.000}
\pndef{e10/resnet18c10050/sgd/adamw-wd0-shared/normsd}{0.000}
\pndef{e10/resnet18c10050/sgd/adamw-wd0-shared/p2}{76.5}
\pndef{e10/resnet18c10050/sgd/adamw-wd0-shared/p2sd}{0.6}
\pndef{e10/resnet18c10050/sgd/adamw-wd0-shared/probe}{56.4}
\pndef{e10/resnet18c10050/sgd/adamw-wd0-shared/probesd}{0.4}
\pndef{e10/resnet18c10050/sgd/adamw-wd0-shared/restored}{20.5}
\pndef{e10/resnet18c10050/sgd/adamw-wd0-shared/restoredsd}{0.5}
\pndef{e10/resnet18c10050/sgd/adamw-wd0.0001-separatenone/end}{20.3}
\pndef{e10/resnet18c10050/sgd/adamw-wd0.0001-separatenone/endsd}{0.3}
\pndef{e10/resnet18c10050/sgd/adamw-wd0.0001-separatenone/norm}{1.000}
\pndef{e10/resnet18c10050/sgd/adamw-wd0.0001-separatenone/normsd}{0.000}
\pndef{e10/resnet18c10050/sgd/adamw-wd0.0001-separatenone/p2}{76.3}
\pndef{e10/resnet18c10050/sgd/adamw-wd0.0001-separatenone/p2sd}{0.5}
\pndef{e10/resnet18c10050/sgd/adamw-wd0.0001-separatenone/probe}{56.6}
\pndef{e10/resnet18c10050/sgd/adamw-wd0.0001-separatenone/probesd}{0.9}
\pndef{e10/resnet18c10050/sgd/adamw-wd0.0001-separatenone/restored}{20.3}
\pndef{e10/resnet18c10050/sgd/adamw-wd0.0001-separatenone/restoredsd}{0.3}
\pndef{e10/resnet18c10050/sgd/adamw-wd0.0001-separatezeros/end}{20.2}
\pndef{e10/resnet18c10050/sgd/adamw-wd0.0001-separatezeros/endsd}{0.5}
\pndef{e10/resnet18c10050/sgd/adamw-wd0.0001-separatezeros/norm}{1.000}
\pndef{e10/resnet18c10050/sgd/adamw-wd0.0001-separatezeros/normsd}{0.000}
\pndef{e10/resnet18c10050/sgd/adamw-wd0.0001-separatezeros/p2}{76.2}
\pndef{e10/resnet18c10050/sgd/adamw-wd0.0001-separatezeros/p2sd}{0.4}
\pndef{e10/resnet18c10050/sgd/adamw-wd0.0001-separatezeros/probe}{56.4}
\pndef{e10/resnet18c10050/sgd/adamw-wd0.0001-separatezeros/probesd}{0.3}
\pndef{e10/resnet18c10050/sgd/adamw-wd0.0001-separatezeros/restored}{20.2}
\pndef{e10/resnet18c10050/sgd/adamw-wd0.0001-separatezeros/restoredsd}{0.5}
\pndef{e10/resnet18c10050/sgd/adamw-wd0.0001-shared/end}{20.3}
\pndef{e10/resnet18c10050/sgd/adamw-wd0.0001-shared/endsd}{0.5}
\pndef{e10/resnet18c10050/sgd/adamw-wd0.0001-shared/norm}{1.000}
\pndef{e10/resnet18c10050/sgd/adamw-wd0.0001-shared/normsd}{0.000}
\pndef{e10/resnet18c10050/sgd/adamw-wd0.0001-shared/p2}{76.5}
\pndef{e10/resnet18c10050/sgd/adamw-wd0.0001-shared/p2sd}{0.7}
\pndef{e10/resnet18c10050/sgd/adamw-wd0.0001-shared/probe}{56.3}
\pndef{e10/resnet18c10050/sgd/adamw-wd0.0001-shared/probesd}{0.4}
\pndef{e10/resnet18c10050/sgd/adamw-wd0.0001-shared/restored}{20.3}
\pndef{e10/resnet18c10050/sgd/adamw-wd0.0001-shared/restoredsd}{0.5}
\pndef{e10/resnet18c10050/sgd/adamw-wd0.0005-separatenone/end}{20.5}
\pndef{e10/resnet18c10050/sgd/adamw-wd0.0005-separatenone/endsd}{0.4}
\pndef{e10/resnet18c10050/sgd/adamw-wd0.0005-separatenone/norm}{1.000}
\pndef{e10/resnet18c10050/sgd/adamw-wd0.0005-separatenone/normsd}{0.000}
\pndef{e10/resnet18c10050/sgd/adamw-wd0.0005-separatenone/p2}{76.5}
\pndef{e10/resnet18c10050/sgd/adamw-wd0.0005-separatenone/p2sd}{0.2}
\pndef{e10/resnet18c10050/sgd/adamw-wd0.0005-separatenone/probe}{56.3}
\pndef{e10/resnet18c10050/sgd/adamw-wd0.0005-separatenone/probesd}{0.6}
\pndef{e10/resnet18c10050/sgd/adamw-wd0.0005-separatenone/restored}{20.5}
\pndef{e10/resnet18c10050/sgd/adamw-wd0.0005-separatenone/restoredsd}{0.4}
\pndef{e10/resnet18c10050/sgd/adamw-wd0.0005-separatezeros/end}{20.5}
\pndef{e10/resnet18c10050/sgd/adamw-wd0.0005-separatezeros/endsd}{0.8}
\pndef{e10/resnet18c10050/sgd/adamw-wd0.0005-separatezeros/norm}{0.999}
\pndef{e10/resnet18c10050/sgd/adamw-wd0.0005-separatezeros/normsd}{0.000}
\pndef{e10/resnet18c10050/sgd/adamw-wd0.0005-separatezeros/p2}{76.3}
\pndef{e10/resnet18c10050/sgd/adamw-wd0.0005-separatezeros/p2sd}{0.5}
\pndef{e10/resnet18c10050/sgd/adamw-wd0.0005-separatezeros/probe}{56.0}
\pndef{e10/resnet18c10050/sgd/adamw-wd0.0005-separatezeros/probesd}{0.7}
\pndef{e10/resnet18c10050/sgd/adamw-wd0.0005-separatezeros/restored}{20.5}
\pndef{e10/resnet18c10050/sgd/adamw-wd0.0005-separatezeros/restoredsd}{0.8}
\pndef{e10/resnet18c10050/sgd/adamw-wd0.0005-shared/end}{20.5}
\pndef{e10/resnet18c10050/sgd/adamw-wd0.0005-shared/endsd}{0.6}
\pndef{e10/resnet18c10050/sgd/adamw-wd0.0005-shared/norm}{0.999}
\pndef{e10/resnet18c10050/sgd/adamw-wd0.0005-shared/normsd}{0.000}
\pndef{e10/resnet18c10050/sgd/adamw-wd0.0005-shared/p2}{76.4}
\pndef{e10/resnet18c10050/sgd/adamw-wd0.0005-shared/p2sd}{0.6}
\pndef{e10/resnet18c10050/sgd/adamw-wd0.0005-shared/probe}{56.3}
\pndef{e10/resnet18c10050/sgd/adamw-wd0.0005-shared/probesd}{0.3}
\pndef{e10/resnet18c10050/sgd/adamw-wd0.0005-shared/restored}{20.5}
\pndef{e10/resnet18c10050/sgd/adamw-wd0.0005-shared/restoredsd}{0.6}
\pndef{e10/resnet18c10050/sgd/n}{5}
\pndef{e10/resnet18c10050/sgd/p1acc}{69.7}
\pndef{e10/resnet18c10050/sgd/p1accsd}{0.2}
\pndef{e10/resnet18c10050/sgd/sgd-wd0-separatenone/end}{46.0}
\pndef{e10/resnet18c10050/sgd/sgd-wd0-separatenone/endsd}{0.7}
\pndef{e10/resnet18c10050/sgd/sgd-wd0-separatenone/norm}{1.000}
\pndef{e10/resnet18c10050/sgd/sgd-wd0-separatenone/normsd}{0.000}
\pndef{e10/resnet18c10050/sgd/sgd-wd0-separatenone/p2}{75.3}
\pndef{e10/resnet18c10050/sgd/sgd-wd0-separatenone/p2sd}{0.4}
\pndef{e10/resnet18c10050/sgd/sgd-wd0-separatenone/probe}{60.4}
\pndef{e10/resnet18c10050/sgd/sgd-wd0-separatenone/probesd}{0.6}
\pndef{e10/resnet18c10050/sgd/sgd-wd0-separatenone/restored}{46.0}
\pndef{e10/resnet18c10050/sgd/sgd-wd0-separatenone/restoredsd}{0.7}
\pndef{e10/resnet18c10050/sgd/sgd-wd0-separatezeros/end}{45.8}
\pndef{e10/resnet18c10050/sgd/sgd-wd0-separatezeros/endsd}{0.8}
\pndef{e10/resnet18c10050/sgd/sgd-wd0-separatezeros/norm}{1.000}
\pndef{e10/resnet18c10050/sgd/sgd-wd0-separatezeros/normsd}{0.000}
\pndef{e10/resnet18c10050/sgd/sgd-wd0-separatezeros/p2}{75.2}
\pndef{e10/resnet18c10050/sgd/sgd-wd0-separatezeros/p2sd}{0.2}
\pndef{e10/resnet18c10050/sgd/sgd-wd0-separatezeros/probe}{60.7}
\pndef{e10/resnet18c10050/sgd/sgd-wd0-separatezeros/probesd}{0.6}
\pndef{e10/resnet18c10050/sgd/sgd-wd0-separatezeros/restored}{45.8}
\pndef{e10/resnet18c10050/sgd/sgd-wd0-separatezeros/restoredsd}{0.8}
\pndef{e10/resnet18c10050/sgd/sgd-wd0-shared/end}{46.0}
\pndef{e10/resnet18c10050/sgd/sgd-wd0-shared/endsd}{0.7}
\pndef{e10/resnet18c10050/sgd/sgd-wd0-shared/norm}{1.000}
\pndef{e10/resnet18c10050/sgd/sgd-wd0-shared/normsd}{0.000}
\pndef{e10/resnet18c10050/sgd/sgd-wd0-shared/p2}{75.2}
\pndef{e10/resnet18c10050/sgd/sgd-wd0-shared/p2sd}{0.1}
\pndef{e10/resnet18c10050/sgd/sgd-wd0-shared/probe}{60.5}
\pndef{e10/resnet18c10050/sgd/sgd-wd0-shared/probesd}{0.6}
\pndef{e10/resnet18c10050/sgd/sgd-wd0-shared/restored}{46.0}
\pndef{e10/resnet18c10050/sgd/sgd-wd0-shared/restoredsd}{0.7}
\pndef{e10/resnet18c10050/sgd/sgd-wd0.0001-separatenone/end}{45.4}
\pndef{e10/resnet18c10050/sgd/sgd-wd0.0001-separatenone/endsd}{0.7}
\pndef{e10/resnet18c10050/sgd/sgd-wd0.0001-separatenone/norm}{1.000}
\pndef{e10/resnet18c10050/sgd/sgd-wd0.0001-separatenone/normsd}{0.000}
\pndef{e10/resnet18c10050/sgd/sgd-wd0.0001-separatenone/p2}{75.5}
\pndef{e10/resnet18c10050/sgd/sgd-wd0.0001-separatenone/p2sd}{0.3}
\pndef{e10/resnet18c10050/sgd/sgd-wd0.0001-separatenone/probe}{60.2}
\pndef{e10/resnet18c10050/sgd/sgd-wd0.0001-separatenone/probesd}{0.6}
\pndef{e10/resnet18c10050/sgd/sgd-wd0.0001-separatenone/restored}{45.4}
\pndef{e10/resnet18c10050/sgd/sgd-wd0.0001-separatenone/restoredsd}{0.7}
\pndef{e10/resnet18c10050/sgd/sgd-wd0.0001-separatezeros/end}{45.3}
\pndef{e10/resnet18c10050/sgd/sgd-wd0.0001-separatezeros/endsd}{0.9}
\pndef{e10/resnet18c10050/sgd/sgd-wd0.0001-separatezeros/norm}{0.903}
\pndef{e10/resnet18c10050/sgd/sgd-wd0.0001-separatezeros/normsd}{0.000}
\pndef{e10/resnet18c10050/sgd/sgd-wd0.0001-separatezeros/p2}{75.5}
\pndef{e10/resnet18c10050/sgd/sgd-wd0.0001-separatezeros/p2sd}{0.3}
\pndef{e10/resnet18c10050/sgd/sgd-wd0.0001-separatezeros/probe}{60.2}
\pndef{e10/resnet18c10050/sgd/sgd-wd0.0001-separatezeros/probesd}{0.7}
\pndef{e10/resnet18c10050/sgd/sgd-wd0.0001-separatezeros/restored}{45.3}
\pndef{e10/resnet18c10050/sgd/sgd-wd0.0001-separatezeros/restoredsd}{0.9}
\pndef{e10/resnet18c10050/sgd/sgd-wd0.0001-shared/end}{45.2}
\pndef{e10/resnet18c10050/sgd/sgd-wd0.0001-shared/endsd}{0.7}
\pndef{e10/resnet18c10050/sgd/sgd-wd0.0001-shared/norm}{0.903}
\pndef{e10/resnet18c10050/sgd/sgd-wd0.0001-shared/normsd}{0.000}
\pndef{e10/resnet18c10050/sgd/sgd-wd0.0001-shared/p2}{75.4}
\pndef{e10/resnet18c10050/sgd/sgd-wd0.0001-shared/p2sd}{0.3}
\pndef{e10/resnet18c10050/sgd/sgd-wd0.0001-shared/probe}{59.8}
\pndef{e10/resnet18c10050/sgd/sgd-wd0.0001-shared/probesd}{0.7}
\pndef{e10/resnet18c10050/sgd/sgd-wd0.0001-shared/restored}{45.2}
\pndef{e10/resnet18c10050/sgd/sgd-wd0.0001-shared/restoredsd}{0.7}
\pndef{e10/resnet18c10050/sgd/sgd-wd0.0005-separatenone/end}{42.3}
\pndef{e10/resnet18c10050/sgd/sgd-wd0.0005-separatenone/endsd}{1.0}
\pndef{e10/resnet18c10050/sgd/sgd-wd0.0005-separatenone/norm}{1.000}
\pndef{e10/resnet18c10050/sgd/sgd-wd0.0005-separatenone/normsd}{0.000}
\pndef{e10/resnet18c10050/sgd/sgd-wd0.0005-separatenone/p2}{76.4}
\pndef{e10/resnet18c10050/sgd/sgd-wd0.0005-separatenone/p2sd}{0.4}
\pndef{e10/resnet18c10050/sgd/sgd-wd0.0005-separatenone/probe}{59.5}
\pndef{e10/resnet18c10050/sgd/sgd-wd0.0005-separatenone/probesd}{0.8}
\pndef{e10/resnet18c10050/sgd/sgd-wd0.0005-separatenone/restored}{42.3}
\pndef{e10/resnet18c10050/sgd/sgd-wd0.0005-separatenone/restoredsd}{1.0}
\pndef{e10/resnet18c10050/sgd/sgd-wd0.0005-separatezeros/end}{42.3}
\pndef{e10/resnet18c10050/sgd/sgd-wd0.0005-separatezeros/endsd}{0.9}
\pndef{e10/resnet18c10050/sgd/sgd-wd0.0005-separatezeros/norm}{0.600}
\pndef{e10/resnet18c10050/sgd/sgd-wd0.0005-separatezeros/normsd}{0.000}
\pndef{e10/resnet18c10050/sgd/sgd-wd0.0005-separatezeros/p2}{76.4}
\pndef{e10/resnet18c10050/sgd/sgd-wd0.0005-separatezeros/p2sd}{0.5}
\pndef{e10/resnet18c10050/sgd/sgd-wd0.0005-separatezeros/probe}{59.5}
\pndef{e10/resnet18c10050/sgd/sgd-wd0.0005-separatezeros/probesd}{0.5}
\pndef{e10/resnet18c10050/sgd/sgd-wd0.0005-separatezeros/restored}{42.3}
\pndef{e10/resnet18c10050/sgd/sgd-wd0.0005-separatezeros/restoredsd}{0.9}
\pndef{e10/resnet18c10050/sgd/sgd-wd0.0005-shared/end}{42.5}
\pndef{e10/resnet18c10050/sgd/sgd-wd0.0005-shared/endsd}{1.1}
\pndef{e10/resnet18c10050/sgd/sgd-wd0.0005-shared/norm}{0.600}
\pndef{e10/resnet18c10050/sgd/sgd-wd0.0005-shared/normsd}{0.000}
\pndef{e10/resnet18c10050/sgd/sgd-wd0.0005-shared/p2}{76.5}
\pndef{e10/resnet18c10050/sgd/sgd-wd0.0005-shared/p2sd}{0.5}
\pndef{e10/resnet18c10050/sgd/sgd-wd0.0005-shared/probe}{59.4}
\pndef{e10/resnet18c10050/sgd/sgd-wd0.0005-shared/probesd}{0.5}
\pndef{e10/resnet18c10050/sgd/sgd-wd0.0005-shared/restored}{42.5}
\pndef{e10/resnet18c10050/sgd/sgd-wd0.0005-shared/restoredsd}{1.1}
\pndef{e10/source}{per-seed}
\pndef{e10p/hybridhh/adaml2/adaml2-wd0-separatenone/erasure/ci}{[0.0, 0.0]}
\pndef{e10p/hybridhh/adaml2/adaml2-wd0-separatenone/erasure/diff}{0.0}
\pndef{e10p/hybridhh/adaml2/adaml2-wd0-separatenone/erasure/hw}{0.0}
\pndef{e10p/hybridhh/adaml2/adaml2-wd0-separatenone/erasure/n}{5}
\pndef{e10p/hybridhh/adaml2/adaml2-wd0-separatenone/erasure/p}{--}
\pndef{e10p/hybridhh/adaml2/adaml2-wd0-separatenone/erasure/wins}{0/5}
\pndef{e10p/hybridhh/adaml2/adaml2-wd0-separatezeros/erasure/ci}{[0.0, 0.0]}
\pndef{e10p/hybridhh/adaml2/adaml2-wd0-separatezeros/erasure/diff}{0.0}
\pndef{e10p/hybridhh/adaml2/adaml2-wd0-separatezeros/erasure/hw}{0.0}
\pndef{e10p/hybridhh/adaml2/adaml2-wd0-separatezeros/erasure/n}{5}
\pndef{e10p/hybridhh/adaml2/adaml2-wd0-separatezeros/erasure/p}{--}
\pndef{e10p/hybridhh/adaml2/adaml2-wd0-separatezeros/erasure/wins}{0/5}
\pndef{e10p/hybridhh/adaml2/adaml2-wd0-shared/erasure/ci}{[0.0, 0.0]}
\pndef{e10p/hybridhh/adaml2/adaml2-wd0-shared/erasure/diff}{0.0}
\pndef{e10p/hybridhh/adaml2/adaml2-wd0-shared/erasure/hw}{0.0}
\pndef{e10p/hybridhh/adaml2/adaml2-wd0-shared/erasure/n}{5}
\pndef{e10p/hybridhh/adaml2/adaml2-wd0-shared/erasure/p}{--}
\pndef{e10p/hybridhh/adaml2/adaml2-wd0-shared/erasure/wins}{0/5}
\pndef{e10p/hybridhh/adaml2/adaml2-wd0.0001-separatenone/erasure/ci}{[0.0, 0.0]}
\pndef{e10p/hybridhh/adaml2/adaml2-wd0.0001-separatenone/erasure/diff}{0.0}
\pndef{e10p/hybridhh/adaml2/adaml2-wd0.0001-separatenone/erasure/hw}{0.0}
\pndef{e10p/hybridhh/adaml2/adaml2-wd0.0001-separatenone/erasure/n}{5}
\pndef{e10p/hybridhh/adaml2/adaml2-wd0.0001-separatenone/erasure/p}{--}
\pndef{e10p/hybridhh/adaml2/adaml2-wd0.0001-separatenone/erasure/wins}{0/5}
\pndef{e10p/hybridhh/adaml2/adaml2-wd0.0001-separatezeros/erasure/ci}{[$+$14.2, $+$43.4]}
\pndef{e10p/hybridhh/adaml2/adaml2-wd0.0001-separatezeros/erasure/diff}{$+$28.8}
\pndef{e10p/hybridhh/adaml2/adaml2-wd0.0001-separatezeros/erasure/hw}{14.6}
\pndef{e10p/hybridhh/adaml2/adaml2-wd0.0001-separatezeros/erasure/n}{5}
\pndef{e10p/hybridhh/adaml2/adaml2-wd0.0001-separatezeros/erasure/p}{0.005}
\pndef{e10p/hybridhh/adaml2/adaml2-wd0.0001-separatezeros/erasure/wins}{5/5}
\pndef{e10p/hybridhh/adaml2/adaml2-wd0.0001-shared/erasure/ci}{[$+$14.5, $+$43.1]}
\pndef{e10p/hybridhh/adaml2/adaml2-wd0.0001-shared/erasure/diff}{$+$28.8}
\pndef{e10p/hybridhh/adaml2/adaml2-wd0.0001-shared/erasure/hw}{14.3}
\pndef{e10p/hybridhh/adaml2/adaml2-wd0.0001-shared/erasure/n}{5}
\pndef{e10p/hybridhh/adaml2/adaml2-wd0.0001-shared/erasure/p}{0.005}
\pndef{e10p/hybridhh/adaml2/adaml2-wd0.0001-shared/erasure/wins}{5/5}
\pndef{e10p/hybridhh/adaml2/adaml2-wd0.0005-separatenone/erasure/ci}{[0.0, 0.0]}
\pndef{e10p/hybridhh/adaml2/adaml2-wd0.0005-separatenone/erasure/diff}{0.0}
\pndef{e10p/hybridhh/adaml2/adaml2-wd0.0005-separatenone/erasure/hw}{0.0}
\pndef{e10p/hybridhh/adaml2/adaml2-wd0.0005-separatenone/erasure/n}{5}
\pndef{e10p/hybridhh/adaml2/adaml2-wd0.0005-separatenone/erasure/p}{--}
\pndef{e10p/hybridhh/adaml2/adaml2-wd0.0005-separatenone/erasure/wins}{0/5}
\pndef{e10p/hybridhh/adaml2/adaml2-wd0.0005-separatezeros/erasure/ci}{[$+$20.2, $+$37.9]}
\pndef{e10p/hybridhh/adaml2/adaml2-wd0.0005-separatezeros/erasure/diff}{$+$29.1}
\pndef{e10p/hybridhh/adaml2/adaml2-wd0.0005-separatezeros/erasure/hw}{8.8}
\pndef{e10p/hybridhh/adaml2/adaml2-wd0.0005-separatezeros/erasure/n}{5}
\pndef{e10p/hybridhh/adaml2/adaml2-wd0.0005-separatezeros/erasure/p}{$<$0.001}
\pndef{e10p/hybridhh/adaml2/adaml2-wd0.0005-separatezeros/erasure/wins}{5/5}
\pndef{e10p/hybridhh/adaml2/adaml2-wd0.0005-shared/erasure/ci}{[$+$19.7, $+$37.7]}
\pndef{e10p/hybridhh/adaml2/adaml2-wd0.0005-shared/erasure/diff}{$+$28.7}
\pndef{e10p/hybridhh/adaml2/adaml2-wd0.0005-shared/erasure/hw}{9.0}
\pndef{e10p/hybridhh/adaml2/adaml2-wd0.0005-shared/erasure/n}{5}
\pndef{e10p/hybridhh/adaml2/adaml2-wd0.0005-shared/erasure/p}{$<$0.001}
\pndef{e10p/hybridhh/adaml2/adaml2-wd0.0005-shared/erasure/wins}{5/5}
\pndef{e10p/hybridhh/adaml2/adamw-wd0-separatenone/erasure/ci}{[0.0, 0.0]}
\pndef{e10p/hybridhh/adaml2/adamw-wd0-separatenone/erasure/diff}{0.0}
\pndef{e10p/hybridhh/adaml2/adamw-wd0-separatenone/erasure/hw}{0.0}
\pndef{e10p/hybridhh/adaml2/adamw-wd0-separatenone/erasure/n}{5}
\pndef{e10p/hybridhh/adaml2/adamw-wd0-separatenone/erasure/p}{--}
\pndef{e10p/hybridhh/adaml2/adamw-wd0-separatenone/erasure/wins}{0/5}
\pndef{e10p/hybridhh/adaml2/adamw-wd0-separatezeros/erasure/ci}{[0.0, 0.0]}
\pndef{e10p/hybridhh/adaml2/adamw-wd0-separatezeros/erasure/diff}{0.0}
\pndef{e10p/hybridhh/adaml2/adamw-wd0-separatezeros/erasure/hw}{0.0}
\pndef{e10p/hybridhh/adaml2/adamw-wd0-separatezeros/erasure/n}{5}
\pndef{e10p/hybridhh/adaml2/adamw-wd0-separatezeros/erasure/p}{--}
\pndef{e10p/hybridhh/adaml2/adamw-wd0-separatezeros/erasure/wins}{0/5}
\pndef{e10p/hybridhh/adaml2/adamw-wd0-shared/erasure/ci}{[0.0, 0.0]}
\pndef{e10p/hybridhh/adaml2/adamw-wd0-shared/erasure/diff}{0.0}
\pndef{e10p/hybridhh/adaml2/adamw-wd0-shared/erasure/hw}{0.0}
\pndef{e10p/hybridhh/adaml2/adamw-wd0-shared/erasure/n}{5}
\pndef{e10p/hybridhh/adaml2/adamw-wd0-shared/erasure/p}{--}
\pndef{e10p/hybridhh/adaml2/adamw-wd0-shared/erasure/wins}{0/5}
\pndef{e10p/hybridhh/adaml2/adamw-wd0.0001-separatenone/erasure/ci}{[0.0, 0.0]}
\pndef{e10p/hybridhh/adaml2/adamw-wd0.0001-separatenone/erasure/diff}{0.0}
\pndef{e10p/hybridhh/adaml2/adamw-wd0.0001-separatenone/erasure/hw}{0.0}
\pndef{e10p/hybridhh/adaml2/adamw-wd0.0001-separatenone/erasure/n}{5}
\pndef{e10p/hybridhh/adaml2/adamw-wd0.0001-separatenone/erasure/p}{--}
\pndef{e10p/hybridhh/adaml2/adamw-wd0.0001-separatenone/erasure/wins}{0/5}
\pndef{e10p/hybridhh/adaml2/adamw-wd0.0001-separatezeros/erasure/ci}{[0.0, 0.0]}
\pndef{e10p/hybridhh/adaml2/adamw-wd0.0001-separatezeros/erasure/diff}{0.0}
\pndef{e10p/hybridhh/adaml2/adamw-wd0.0001-separatezeros/erasure/hw}{0.0}
\pndef{e10p/hybridhh/adaml2/adamw-wd0.0001-separatezeros/erasure/n}{5}
\pndef{e10p/hybridhh/adaml2/adamw-wd0.0001-separatezeros/erasure/p}{--}
\pndef{e10p/hybridhh/adaml2/adamw-wd0.0001-separatezeros/erasure/wins}{0/5}
\pndef{e10p/hybridhh/adaml2/adamw-wd0.0001-shared/erasure/ci}{[0.0, 0.0]}
\pndef{e10p/hybridhh/adaml2/adamw-wd0.0001-shared/erasure/diff}{0.0}
\pndef{e10p/hybridhh/adaml2/adamw-wd0.0001-shared/erasure/hw}{0.0}
\pndef{e10p/hybridhh/adaml2/adamw-wd0.0001-shared/erasure/n}{5}
\pndef{e10p/hybridhh/adaml2/adamw-wd0.0001-shared/erasure/p}{--}
\pndef{e10p/hybridhh/adaml2/adamw-wd0.0001-shared/erasure/wins}{0/5}
\pndef{e10p/hybridhh/adaml2/adamw-wd0.0005-separatenone/erasure/ci}{[0.0, 0.0]}
\pndef{e10p/hybridhh/adaml2/adamw-wd0.0005-separatenone/erasure/diff}{0.0}
\pndef{e10p/hybridhh/adaml2/adamw-wd0.0005-separatenone/erasure/hw}{0.0}
\pndef{e10p/hybridhh/adaml2/adamw-wd0.0005-separatenone/erasure/n}{5}
\pndef{e10p/hybridhh/adaml2/adamw-wd0.0005-separatenone/erasure/p}{--}
\pndef{e10p/hybridhh/adaml2/adamw-wd0.0005-separatenone/erasure/wins}{0/5}
\pndef{e10p/hybridhh/adaml2/adamw-wd0.0005-separatezeros/erasure/ci}{[0.0, 0.0]}
\pndef{e10p/hybridhh/adaml2/adamw-wd0.0005-separatezeros/erasure/diff}{0.0}
\pndef{e10p/hybridhh/adaml2/adamw-wd0.0005-separatezeros/erasure/hw}{0.0}
\pndef{e10p/hybridhh/adaml2/adamw-wd0.0005-separatezeros/erasure/n}{5}
\pndef{e10p/hybridhh/adaml2/adamw-wd0.0005-separatezeros/erasure/p}{--}
\pndef{e10p/hybridhh/adaml2/adamw-wd0.0005-separatezeros/erasure/wins}{0/5}
\pndef{e10p/hybridhh/adaml2/adamw-wd0.0005-shared/erasure/ci}{[0.0, 0.0]}
\pndef{e10p/hybridhh/adaml2/adamw-wd0.0005-shared/erasure/diff}{0.0}
\pndef{e10p/hybridhh/adaml2/adamw-wd0.0005-shared/erasure/hw}{0.0}
\pndef{e10p/hybridhh/adaml2/adamw-wd0.0005-shared/erasure/n}{5}
\pndef{e10p/hybridhh/adaml2/adamw-wd0.0005-shared/erasure/p}{--}
\pndef{e10p/hybridhh/adaml2/adamw-wd0.0005-shared/erasure/wins}{0/5}
\pndef{e10p/hybridhh/adaml2/sgd-wd0-separatenone/erasure/ci}{[0.0, 0.0]}
\pndef{e10p/hybridhh/adaml2/sgd-wd0-separatenone/erasure/diff}{0.0}
\pndef{e10p/hybridhh/adaml2/sgd-wd0-separatenone/erasure/hw}{0.0}
\pndef{e10p/hybridhh/adaml2/sgd-wd0-separatenone/erasure/n}{5}
\pndef{e10p/hybridhh/adaml2/sgd-wd0-separatenone/erasure/p}{--}
\pndef{e10p/hybridhh/adaml2/sgd-wd0-separatenone/erasure/wins}{0/5}
\pndef{e10p/hybridhh/adaml2/sgd-wd0-separatezeros/erasure/ci}{[0.0, 0.0]}
\pndef{e10p/hybridhh/adaml2/sgd-wd0-separatezeros/erasure/diff}{0.0}
\pndef{e10p/hybridhh/adaml2/sgd-wd0-separatezeros/erasure/hw}{0.0}
\pndef{e10p/hybridhh/adaml2/sgd-wd0-separatezeros/erasure/n}{5}
\pndef{e10p/hybridhh/adaml2/sgd-wd0-separatezeros/erasure/p}{--}
\pndef{e10p/hybridhh/adaml2/sgd-wd0-separatezeros/erasure/wins}{0/5}
\pndef{e10p/hybridhh/adaml2/sgd-wd0-shared/erasure/ci}{[0.0, 0.0]}
\pndef{e10p/hybridhh/adaml2/sgd-wd0-shared/erasure/diff}{0.0}
\pndef{e10p/hybridhh/adaml2/sgd-wd0-shared/erasure/hw}{0.0}
\pndef{e10p/hybridhh/adaml2/sgd-wd0-shared/erasure/n}{5}
\pndef{e10p/hybridhh/adaml2/sgd-wd0-shared/erasure/p}{--}
\pndef{e10p/hybridhh/adaml2/sgd-wd0-shared/erasure/wins}{0/5}
\pndef{e10p/hybridhh/adaml2/sgd-wd0.0001-separatenone/erasure/ci}{[0.0, 0.0]}
\pndef{e10p/hybridhh/adaml2/sgd-wd0.0001-separatenone/erasure/diff}{0.0}
\pndef{e10p/hybridhh/adaml2/sgd-wd0.0001-separatenone/erasure/hw}{0.0}
\pndef{e10p/hybridhh/adaml2/sgd-wd0.0001-separatenone/erasure/n}{5}
\pndef{e10p/hybridhh/adaml2/sgd-wd0.0001-separatenone/erasure/p}{--}
\pndef{e10p/hybridhh/adaml2/sgd-wd0.0001-separatenone/erasure/wins}{0/5}
\pndef{e10p/hybridhh/adaml2/sgd-wd0.0001-separatezeros/erasure/ci}{[0.0, 0.0]}
\pndef{e10p/hybridhh/adaml2/sgd-wd0.0001-separatezeros/erasure/diff}{0.0}
\pndef{e10p/hybridhh/adaml2/sgd-wd0.0001-separatezeros/erasure/hw}{0.0}
\pndef{e10p/hybridhh/adaml2/sgd-wd0.0001-separatezeros/erasure/n}{5}
\pndef{e10p/hybridhh/adaml2/sgd-wd0.0001-separatezeros/erasure/p}{--}
\pndef{e10p/hybridhh/adaml2/sgd-wd0.0001-separatezeros/erasure/wins}{0/5}
\pndef{e10p/hybridhh/adaml2/sgd-wd0.0001-shared/erasure/ci}{[0.0, 0.0]}
\pndef{e10p/hybridhh/adaml2/sgd-wd0.0001-shared/erasure/diff}{0.0}
\pndef{e10p/hybridhh/adaml2/sgd-wd0.0001-shared/erasure/hw}{0.0}
\pndef{e10p/hybridhh/adaml2/sgd-wd0.0001-shared/erasure/n}{5}
\pndef{e10p/hybridhh/adaml2/sgd-wd0.0001-shared/erasure/p}{0.374}
\pndef{e10p/hybridhh/adaml2/sgd-wd0.0001-shared/erasure/wins}{0/5}
\pndef{e10p/hybridhh/adaml2/sgd-wd0.0005-separatenone/erasure/ci}{[0.0, 0.0]}
\pndef{e10p/hybridhh/adaml2/sgd-wd0.0005-separatenone/erasure/diff}{0.0}
\pndef{e10p/hybridhh/adaml2/sgd-wd0.0005-separatenone/erasure/hw}{0.0}
\pndef{e10p/hybridhh/adaml2/sgd-wd0.0005-separatenone/erasure/n}{5}
\pndef{e10p/hybridhh/adaml2/sgd-wd0.0005-separatenone/erasure/p}{--}
\pndef{e10p/hybridhh/adaml2/sgd-wd0.0005-separatenone/erasure/wins}{0/5}
\pndef{e10p/hybridhh/adaml2/sgd-wd0.0005-separatezeros/erasure/ci}{[0.0, 0.0]}
\pndef{e10p/hybridhh/adaml2/sgd-wd0.0005-separatezeros/erasure/diff}{0.0}
\pndef{e10p/hybridhh/adaml2/sgd-wd0.0005-separatezeros/erasure/hw}{0.0}
\pndef{e10p/hybridhh/adaml2/sgd-wd0.0005-separatezeros/erasure/n}{5}
\pndef{e10p/hybridhh/adaml2/sgd-wd0.0005-separatezeros/erasure/p}{--}
\pndef{e10p/hybridhh/adaml2/sgd-wd0.0005-separatezeros/erasure/wins}{0/5}
\pndef{e10p/hybridhh/adaml2/sgd-wd0.0005-shared/erasure/ci}{[0.0, 0.0]}
\pndef{e10p/hybridhh/adaml2/sgd-wd0.0005-shared/erasure/diff}{0.0}
\pndef{e10p/hybridhh/adaml2/sgd-wd0.0005-shared/erasure/hw}{0.0}
\pndef{e10p/hybridhh/adaml2/sgd-wd0.0005-shared/erasure/n}{5}
\pndef{e10p/hybridhh/adaml2/sgd-wd0.0005-shared/erasure/p}{--}
\pndef{e10p/hybridhh/adaml2/sgd-wd0.0005-shared/erasure/wins}{0/5}
\pndef{e10p/layeredav/adaml2/adaml2-wd0-separatenone/erasure/ci}{[0.0, 0.0]}
\pndef{e10p/layeredav/adaml2/adaml2-wd0-separatenone/erasure/diff}{0.0}
\pndef{e10p/layeredav/adaml2/adaml2-wd0-separatenone/erasure/hw}{0.0}
\pndef{e10p/layeredav/adaml2/adaml2-wd0-separatenone/erasure/n}{5}
\pndef{e10p/layeredav/adaml2/adaml2-wd0-separatenone/erasure/p}{--}
\pndef{e10p/layeredav/adaml2/adaml2-wd0-separatenone/erasure/wins}{0/5}
\pndef{e10p/layeredav/adaml2/adaml2-wd0-separatezeros/erasure/ci}{[0.0, 0.0]}
\pndef{e10p/layeredav/adaml2/adaml2-wd0-separatezeros/erasure/diff}{0.0}
\pndef{e10p/layeredav/adaml2/adaml2-wd0-separatezeros/erasure/hw}{0.0}
\pndef{e10p/layeredav/adaml2/adaml2-wd0-separatezeros/erasure/n}{5}
\pndef{e10p/layeredav/adaml2/adaml2-wd0-separatezeros/erasure/p}{--}
\pndef{e10p/layeredav/adaml2/adaml2-wd0-separatezeros/erasure/wins}{0/5}
\pndef{e10p/layeredav/adaml2/adaml2-wd0-shared/erasure/ci}{[0.0, 0.0]}
\pndef{e10p/layeredav/adaml2/adaml2-wd0-shared/erasure/diff}{0.0}
\pndef{e10p/layeredav/adaml2/adaml2-wd0-shared/erasure/hw}{0.0}
\pndef{e10p/layeredav/adaml2/adaml2-wd0-shared/erasure/n}{5}
\pndef{e10p/layeredav/adaml2/adaml2-wd0-shared/erasure/p}{--}
\pndef{e10p/layeredav/adaml2/adaml2-wd0-shared/erasure/wins}{0/5}
\pndef{e10p/layeredav/adaml2/adaml2-wd0.0001-separatenone/erasure/ci}{[0.0, 0.0]}
\pndef{e10p/layeredav/adaml2/adaml2-wd0.0001-separatenone/erasure/diff}{0.0}
\pndef{e10p/layeredav/adaml2/adaml2-wd0.0001-separatenone/erasure/hw}{0.0}
\pndef{e10p/layeredav/adaml2/adaml2-wd0.0001-separatenone/erasure/n}{5}
\pndef{e10p/layeredav/adaml2/adaml2-wd0.0001-separatenone/erasure/p}{--}
\pndef{e10p/layeredav/adaml2/adaml2-wd0.0001-separatenone/erasure/wins}{0/5}
\pndef{e10p/layeredav/adaml2/adaml2-wd0.0001-separatezeros/erasure/ci}{[$+$8.8, $+$20.6]}
\pndef{e10p/layeredav/adaml2/adaml2-wd0.0001-separatezeros/erasure/diff}{$+$14.7}
\pndef{e10p/layeredav/adaml2/adaml2-wd0.0001-separatezeros/erasure/hw}{5.9}
\pndef{e10p/layeredav/adaml2/adaml2-wd0.0001-separatezeros/erasure/n}{5}
\pndef{e10p/layeredav/adaml2/adaml2-wd0.0001-separatezeros/erasure/p}{0.002}
\pndef{e10p/layeredav/adaml2/adaml2-wd0.0001-separatezeros/erasure/wins}{5/5}
\pndef{e10p/layeredav/adaml2/adaml2-wd0.0001-shared/erasure/ci}{[$+$8.2, $+$21.1]}
\pndef{e10p/layeredav/adaml2/adaml2-wd0.0001-shared/erasure/diff}{$+$14.7}
\pndef{e10p/layeredav/adaml2/adaml2-wd0.0001-shared/erasure/hw}{6.4}
\pndef{e10p/layeredav/adaml2/adaml2-wd0.0001-shared/erasure/n}{5}
\pndef{e10p/layeredav/adaml2/adaml2-wd0.0001-shared/erasure/p}{0.003}
\pndef{e10p/layeredav/adaml2/adaml2-wd0.0001-shared/erasure/wins}{5/5}
\pndef{e10p/layeredav/adaml2/adaml2-wd0.0005-separatenone/erasure/ci}{[0.0, 0.0]}
\pndef{e10p/layeredav/adaml2/adaml2-wd0.0005-separatenone/erasure/diff}{0.0}
\pndef{e10p/layeredav/adaml2/adaml2-wd0.0005-separatenone/erasure/hw}{0.0}
\pndef{e10p/layeredav/adaml2/adaml2-wd0.0005-separatenone/erasure/n}{5}
\pndef{e10p/layeredav/adaml2/adaml2-wd0.0005-separatenone/erasure/p}{--}
\pndef{e10p/layeredav/adaml2/adaml2-wd0.0005-separatenone/erasure/wins}{0/5}
\pndef{e10p/layeredav/adaml2/adaml2-wd0.0005-separatezeros/erasure/ci}{[$+$5.1, $+$16.7]}
\pndef{e10p/layeredav/adaml2/adaml2-wd0.0005-separatezeros/erasure/diff}{$+$10.9}
\pndef{e10p/layeredav/adaml2/adaml2-wd0.0005-separatezeros/erasure/hw}{5.8}
\pndef{e10p/layeredav/adaml2/adaml2-wd0.0005-separatezeros/erasure/n}{5}
\pndef{e10p/layeredav/adaml2/adaml2-wd0.0005-separatezeros/erasure/p}{0.006}
\pndef{e10p/layeredav/adaml2/adaml2-wd0.0005-separatezeros/erasure/wins}{5/5}
\pndef{e10p/layeredav/adaml2/adaml2-wd0.0005-shared/erasure/ci}{[$+$5.2, $+$16.7]}
\pndef{e10p/layeredav/adaml2/adaml2-wd0.0005-shared/erasure/diff}{$+$10.9}
\pndef{e10p/layeredav/adaml2/adaml2-wd0.0005-shared/erasure/hw}{5.7}
\pndef{e10p/layeredav/adaml2/adaml2-wd0.0005-shared/erasure/n}{5}
\pndef{e10p/layeredav/adaml2/adaml2-wd0.0005-shared/erasure/p}{0.006}
\pndef{e10p/layeredav/adaml2/adaml2-wd0.0005-shared/erasure/wins}{5/5}
\pndef{e10p/layeredav/adaml2/adamw-wd0-separatenone/erasure/ci}{[0.0, 0.0]}
\pndef{e10p/layeredav/adaml2/adamw-wd0-separatenone/erasure/diff}{0.0}
\pndef{e10p/layeredav/adaml2/adamw-wd0-separatenone/erasure/hw}{0.0}
\pndef{e10p/layeredav/adaml2/adamw-wd0-separatenone/erasure/n}{5}
\pndef{e10p/layeredav/adaml2/adamw-wd0-separatenone/erasure/p}{--}
\pndef{e10p/layeredav/adaml2/adamw-wd0-separatenone/erasure/wins}{0/5}
\pndef{e10p/layeredav/adaml2/adamw-wd0-separatezeros/erasure/ci}{[0.0, 0.0]}
\pndef{e10p/layeredav/adaml2/adamw-wd0-separatezeros/erasure/diff}{0.0}
\pndef{e10p/layeredav/adaml2/adamw-wd0-separatezeros/erasure/hw}{0.0}
\pndef{e10p/layeredav/adaml2/adamw-wd0-separatezeros/erasure/n}{5}
\pndef{e10p/layeredav/adaml2/adamw-wd0-separatezeros/erasure/p}{--}
\pndef{e10p/layeredav/adaml2/adamw-wd0-separatezeros/erasure/wins}{0/5}
\pndef{e10p/layeredav/adaml2/adamw-wd0-shared/erasure/ci}{[0.0, 0.0]}
\pndef{e10p/layeredav/adaml2/adamw-wd0-shared/erasure/diff}{0.0}
\pndef{e10p/layeredav/adaml2/adamw-wd0-shared/erasure/hw}{0.0}
\pndef{e10p/layeredav/adaml2/adamw-wd0-shared/erasure/n}{5}
\pndef{e10p/layeredav/adaml2/adamw-wd0-shared/erasure/p}{--}
\pndef{e10p/layeredav/adaml2/adamw-wd0-shared/erasure/wins}{0/5}
\pndef{e10p/layeredav/adaml2/adamw-wd0.0001-separatenone/erasure/ci}{[0.0, 0.0]}
\pndef{e10p/layeredav/adaml2/adamw-wd0.0001-separatenone/erasure/diff}{0.0}
\pndef{e10p/layeredav/adaml2/adamw-wd0.0001-separatenone/erasure/hw}{0.0}
\pndef{e10p/layeredav/adaml2/adamw-wd0.0001-separatenone/erasure/n}{5}
\pndef{e10p/layeredav/adaml2/adamw-wd0.0001-separatenone/erasure/p}{--}
\pndef{e10p/layeredav/adaml2/adamw-wd0.0001-separatenone/erasure/wins}{0/5}
\pndef{e10p/layeredav/adaml2/adamw-wd0.0001-separatezeros/erasure/ci}{[0.0, 0.0]}
\pndef{e10p/layeredav/adaml2/adamw-wd0.0001-separatezeros/erasure/diff}{0.0}
\pndef{e10p/layeredav/adaml2/adamw-wd0.0001-separatezeros/erasure/hw}{0.0}
\pndef{e10p/layeredav/adaml2/adamw-wd0.0001-separatezeros/erasure/n}{5}
\pndef{e10p/layeredav/adaml2/adamw-wd0.0001-separatezeros/erasure/p}{--}
\pndef{e10p/layeredav/adaml2/adamw-wd0.0001-separatezeros/erasure/wins}{0/5}
\pndef{e10p/layeredav/adaml2/adamw-wd0.0001-shared/erasure/ci}{[0.0, 0.0]}
\pndef{e10p/layeredav/adaml2/adamw-wd0.0001-shared/erasure/diff}{0.0}
\pndef{e10p/layeredav/adaml2/adamw-wd0.0001-shared/erasure/hw}{0.0}
\pndef{e10p/layeredav/adaml2/adamw-wd0.0001-shared/erasure/n}{5}
\pndef{e10p/layeredav/adaml2/adamw-wd0.0001-shared/erasure/p}{--}
\pndef{e10p/layeredav/adaml2/adamw-wd0.0001-shared/erasure/wins}{0/5}
\pndef{e10p/layeredav/adaml2/adamw-wd0.0005-separatenone/erasure/ci}{[0.0, 0.0]}
\pndef{e10p/layeredav/adaml2/adamw-wd0.0005-separatenone/erasure/diff}{0.0}
\pndef{e10p/layeredav/adaml2/adamw-wd0.0005-separatenone/erasure/hw}{0.0}
\pndef{e10p/layeredav/adaml2/adamw-wd0.0005-separatenone/erasure/n}{5}
\pndef{e10p/layeredav/adaml2/adamw-wd0.0005-separatenone/erasure/p}{--}
\pndef{e10p/layeredav/adaml2/adamw-wd0.0005-separatenone/erasure/wins}{0/5}
\pndef{e10p/layeredav/adaml2/adamw-wd0.0005-separatezeros/erasure/ci}{[0.0, 0.0]}
\pndef{e10p/layeredav/adaml2/adamw-wd0.0005-separatezeros/erasure/diff}{0.0}
\pndef{e10p/layeredav/adaml2/adamw-wd0.0005-separatezeros/erasure/hw}{0.0}
\pndef{e10p/layeredav/adaml2/adamw-wd0.0005-separatezeros/erasure/n}{5}
\pndef{e10p/layeredav/adaml2/adamw-wd0.0005-separatezeros/erasure/p}{--}
\pndef{e10p/layeredav/adaml2/adamw-wd0.0005-separatezeros/erasure/wins}{0/5}
\pndef{e10p/layeredav/adaml2/adamw-wd0.0005-shared/erasure/ci}{[0.0, 0.0]}
\pndef{e10p/layeredav/adaml2/adamw-wd0.0005-shared/erasure/diff}{0.0}
\pndef{e10p/layeredav/adaml2/adamw-wd0.0005-shared/erasure/hw}{0.0}
\pndef{e10p/layeredav/adaml2/adamw-wd0.0005-shared/erasure/n}{5}
\pndef{e10p/layeredav/adaml2/adamw-wd0.0005-shared/erasure/p}{--}
\pndef{e10p/layeredav/adaml2/adamw-wd0.0005-shared/erasure/wins}{0/5}
\pndef{e10p/layeredav/adaml2/sgd-wd0-separatenone/erasure/ci}{[0.0, 0.0]}
\pndef{e10p/layeredav/adaml2/sgd-wd0-separatenone/erasure/diff}{0.0}
\pndef{e10p/layeredav/adaml2/sgd-wd0-separatenone/erasure/hw}{0.0}
\pndef{e10p/layeredav/adaml2/sgd-wd0-separatenone/erasure/n}{5}
\pndef{e10p/layeredav/adaml2/sgd-wd0-separatenone/erasure/p}{--}
\pndef{e10p/layeredav/adaml2/sgd-wd0-separatenone/erasure/wins}{0/5}
\pndef{e10p/layeredav/adaml2/sgd-wd0-separatezeros/erasure/ci}{[0.0, 0.0]}
\pndef{e10p/layeredav/adaml2/sgd-wd0-separatezeros/erasure/diff}{0.0}
\pndef{e10p/layeredav/adaml2/sgd-wd0-separatezeros/erasure/hw}{0.0}
\pndef{e10p/layeredav/adaml2/sgd-wd0-separatezeros/erasure/n}{5}
\pndef{e10p/layeredav/adaml2/sgd-wd0-separatezeros/erasure/p}{--}
\pndef{e10p/layeredav/adaml2/sgd-wd0-separatezeros/erasure/wins}{0/5}
\pndef{e10p/layeredav/adaml2/sgd-wd0-shared/erasure/ci}{[0.0, 0.0]}
\pndef{e10p/layeredav/adaml2/sgd-wd0-shared/erasure/diff}{0.0}
\pndef{e10p/layeredav/adaml2/sgd-wd0-shared/erasure/hw}{0.0}
\pndef{e10p/layeredav/adaml2/sgd-wd0-shared/erasure/n}{5}
\pndef{e10p/layeredav/adaml2/sgd-wd0-shared/erasure/p}{--}
\pndef{e10p/layeredav/adaml2/sgd-wd0-shared/erasure/wins}{0/5}
\pndef{e10p/layeredav/adaml2/sgd-wd0.0001-separatenone/erasure/ci}{[0.0, 0.0]}
\pndef{e10p/layeredav/adaml2/sgd-wd0.0001-separatenone/erasure/diff}{0.0}
\pndef{e10p/layeredav/adaml2/sgd-wd0.0001-separatenone/erasure/hw}{0.0}
\pndef{e10p/layeredav/adaml2/sgd-wd0.0001-separatenone/erasure/n}{5}
\pndef{e10p/layeredav/adaml2/sgd-wd0.0001-separatenone/erasure/p}{--}
\pndef{e10p/layeredav/adaml2/sgd-wd0.0001-separatenone/erasure/wins}{0/5}
\pndef{e10p/layeredav/adaml2/sgd-wd0.0001-separatezeros/erasure/ci}{[0.0, 0.0]}
\pndef{e10p/layeredav/adaml2/sgd-wd0.0001-separatezeros/erasure/diff}{0.0}
\pndef{e10p/layeredav/adaml2/sgd-wd0.0001-separatezeros/erasure/hw}{0.0}
\pndef{e10p/layeredav/adaml2/sgd-wd0.0001-separatezeros/erasure/n}{5}
\pndef{e10p/layeredav/adaml2/sgd-wd0.0001-separatezeros/erasure/p}{--}
\pndef{e10p/layeredav/adaml2/sgd-wd0.0001-separatezeros/erasure/wins}{0/5}
\pndef{e10p/layeredav/adaml2/sgd-wd0.0001-shared/erasure/ci}{[0.0, 0.0]}
\pndef{e10p/layeredav/adaml2/sgd-wd0.0001-shared/erasure/diff}{0.0}
\pndef{e10p/layeredav/adaml2/sgd-wd0.0001-shared/erasure/hw}{0.0}
\pndef{e10p/layeredav/adaml2/sgd-wd0.0001-shared/erasure/n}{5}
\pndef{e10p/layeredav/adaml2/sgd-wd0.0001-shared/erasure/p}{--}
\pndef{e10p/layeredav/adaml2/sgd-wd0.0001-shared/erasure/wins}{0/5}
\pndef{e10p/layeredav/adaml2/sgd-wd0.0005-separatenone/erasure/ci}{[0.0, 0.0]}
\pndef{e10p/layeredav/adaml2/sgd-wd0.0005-separatenone/erasure/diff}{0.0}
\pndef{e10p/layeredav/adaml2/sgd-wd0.0005-separatenone/erasure/hw}{0.0}
\pndef{e10p/layeredav/adaml2/sgd-wd0.0005-separatenone/erasure/n}{5}
\pndef{e10p/layeredav/adaml2/sgd-wd0.0005-separatenone/erasure/p}{--}
\pndef{e10p/layeredav/adaml2/sgd-wd0.0005-separatenone/erasure/wins}{0/5}
\pndef{e10p/layeredav/adaml2/sgd-wd0.0005-separatezeros/erasure/ci}{[0.0, 0.0]}
\pndef{e10p/layeredav/adaml2/sgd-wd0.0005-separatezeros/erasure/diff}{0.0}
\pndef{e10p/layeredav/adaml2/sgd-wd0.0005-separatezeros/erasure/hw}{0.0}
\pndef{e10p/layeredav/adaml2/sgd-wd0.0005-separatezeros/erasure/n}{5}
\pndef{e10p/layeredav/adaml2/sgd-wd0.0005-separatezeros/erasure/p}{--}
\pndef{e10p/layeredav/adaml2/sgd-wd0.0005-separatezeros/erasure/wins}{0/5}
\pndef{e10p/layeredav/adaml2/sgd-wd0.0005-shared/erasure/ci}{[0.0, 0.0]}
\pndef{e10p/layeredav/adaml2/sgd-wd0.0005-shared/erasure/diff}{0.0}
\pndef{e10p/layeredav/adaml2/sgd-wd0.0005-shared/erasure/hw}{0.0}
\pndef{e10p/layeredav/adaml2/sgd-wd0.0005-shared/erasure/n}{5}
\pndef{e10p/layeredav/adaml2/sgd-wd0.0005-shared/erasure/p}{--}
\pndef{e10p/layeredav/adaml2/sgd-wd0.0005-shared/erasure/wins}{0/5}
\pndef{e10p/resnet18c10050/sgd/adaml2-wd0-separatenone/erasure/ci}{[0.0, 0.0]}
\pndef{e10p/resnet18c10050/sgd/adaml2-wd0-separatenone/erasure/diff}{0.0}
\pndef{e10p/resnet18c10050/sgd/adaml2-wd0-separatenone/erasure/hw}{0.0}
\pndef{e10p/resnet18c10050/sgd/adaml2-wd0-separatenone/erasure/n}{5}
\pndef{e10p/resnet18c10050/sgd/adaml2-wd0-separatenone/erasure/p}{--}
\pndef{e10p/resnet18c10050/sgd/adaml2-wd0-separatenone/erasure/wins}{0/5}
\pndef{e10p/resnet18c10050/sgd/adaml2-wd0-separatezeros/erasure/ci}{[0.0, 0.0]}
\pndef{e10p/resnet18c10050/sgd/adaml2-wd0-separatezeros/erasure/diff}{0.0}
\pndef{e10p/resnet18c10050/sgd/adaml2-wd0-separatezeros/erasure/hw}{0.0}
\pndef{e10p/resnet18c10050/sgd/adaml2-wd0-separatezeros/erasure/n}{5}
\pndef{e10p/resnet18c10050/sgd/adaml2-wd0-separatezeros/erasure/p}{--}
\pndef{e10p/resnet18c10050/sgd/adaml2-wd0-separatezeros/erasure/wins}{0/5}
\pndef{e10p/resnet18c10050/sgd/adaml2-wd0-shared/erasure/ci}{[0.0, 0.0]}
\pndef{e10p/resnet18c10050/sgd/adaml2-wd0-shared/erasure/diff}{0.0}
\pndef{e10p/resnet18c10050/sgd/adaml2-wd0-shared/erasure/hw}{0.0}
\pndef{e10p/resnet18c10050/sgd/adaml2-wd0-shared/erasure/n}{5}
\pndef{e10p/resnet18c10050/sgd/adaml2-wd0-shared/erasure/p}{--}
\pndef{e10p/resnet18c10050/sgd/adaml2-wd0-shared/erasure/wins}{0/5}
\pndef{e10p/resnet18c10050/sgd/adaml2-wd0.0001-separatenone/erasure/ci}{[0.0, 0.0]}
\pndef{e10p/resnet18c10050/sgd/adaml2-wd0.0001-separatenone/erasure/diff}{0.0}
\pndef{e10p/resnet18c10050/sgd/adaml2-wd0.0001-separatenone/erasure/hw}{0.0}
\pndef{e10p/resnet18c10050/sgd/adaml2-wd0.0001-separatenone/erasure/n}{5}
\pndef{e10p/resnet18c10050/sgd/adaml2-wd0.0001-separatenone/erasure/p}{--}
\pndef{e10p/resnet18c10050/sgd/adaml2-wd0.0001-separatenone/erasure/wins}{0/5}
\pndef{e10p/resnet18c10050/sgd/adaml2-wd0.0001-separatezeros/erasure/ci}{[$+$16.9, $+$18.6]}
\pndef{e10p/resnet18c10050/sgd/adaml2-wd0.0001-separatezeros/erasure/diff}{$+$17.8}
\pndef{e10p/resnet18c10050/sgd/adaml2-wd0.0001-separatezeros/erasure/hw}{0.9}
\pndef{e10p/resnet18c10050/sgd/adaml2-wd0.0001-separatezeros/erasure/n}{5}
\pndef{e10p/resnet18c10050/sgd/adaml2-wd0.0001-separatezeros/erasure/p}{$<$0.001}
\pndef{e10p/resnet18c10050/sgd/adaml2-wd0.0001-separatezeros/erasure/wins}{5/5}
\pndef{e10p/resnet18c10050/sgd/adaml2-wd0.0001-shared/erasure/ci}{[$+$16.5, $+$18.6]}
\pndef{e10p/resnet18c10050/sgd/adaml2-wd0.0001-shared/erasure/diff}{$+$17.6}
\pndef{e10p/resnet18c10050/sgd/adaml2-wd0.0001-shared/erasure/hw}{1.1}
\pndef{e10p/resnet18c10050/sgd/adaml2-wd0.0001-shared/erasure/n}{5}
\pndef{e10p/resnet18c10050/sgd/adaml2-wd0.0001-shared/erasure/p}{$<$0.001}
\pndef{e10p/resnet18c10050/sgd/adaml2-wd0.0001-shared/erasure/wins}{5/5}
\pndef{e10p/resnet18c10050/sgd/adaml2-wd0.0005-separatenone/erasure/ci}{[0.0, 0.0]}
\pndef{e10p/resnet18c10050/sgd/adaml2-wd0.0005-separatenone/erasure/diff}{0.0}
\pndef{e10p/resnet18c10050/sgd/adaml2-wd0.0005-separatenone/erasure/hw}{0.0}
\pndef{e10p/resnet18c10050/sgd/adaml2-wd0.0005-separatenone/erasure/n}{5}
\pndef{e10p/resnet18c10050/sgd/adaml2-wd0.0005-separatenone/erasure/p}{--}
\pndef{e10p/resnet18c10050/sgd/adaml2-wd0.0005-separatenone/erasure/wins}{0/5}
\pndef{e10p/resnet18c10050/sgd/adaml2-wd0.0005-separatezeros/erasure/ci}{[$+$14.3, $+$17.0]}
\pndef{e10p/resnet18c10050/sgd/adaml2-wd0.0005-separatezeros/erasure/diff}{$+$15.6}
\pndef{e10p/resnet18c10050/sgd/adaml2-wd0.0005-separatezeros/erasure/hw}{1.4}
\pndef{e10p/resnet18c10050/sgd/adaml2-wd0.0005-separatezeros/erasure/n}{5}
\pndef{e10p/resnet18c10050/sgd/adaml2-wd0.0005-separatezeros/erasure/p}{$<$0.001}
\pndef{e10p/resnet18c10050/sgd/adaml2-wd0.0005-separatezeros/erasure/wins}{5/5}
\pndef{e10p/resnet18c10050/sgd/adaml2-wd0.0005-shared/erasure/ci}{[$+$14.2, $+$17.6]}
\pndef{e10p/resnet18c10050/sgd/adaml2-wd0.0005-shared/erasure/diff}{$+$15.9}
\pndef{e10p/resnet18c10050/sgd/adaml2-wd0.0005-shared/erasure/hw}{1.7}
\pndef{e10p/resnet18c10050/sgd/adaml2-wd0.0005-shared/erasure/n}{5}
\pndef{e10p/resnet18c10050/sgd/adaml2-wd0.0005-shared/erasure/p}{$<$0.001}
\pndef{e10p/resnet18c10050/sgd/adaml2-wd0.0005-shared/erasure/wins}{5/5}
\pndef{e10p/resnet18c10050/sgd/adamw-wd0-separatenone/erasure/ci}{[0.0, 0.0]}
\pndef{e10p/resnet18c10050/sgd/adamw-wd0-separatenone/erasure/diff}{0.0}
\pndef{e10p/resnet18c10050/sgd/adamw-wd0-separatenone/erasure/hw}{0.0}
\pndef{e10p/resnet18c10050/sgd/adamw-wd0-separatenone/erasure/n}{5}
\pndef{e10p/resnet18c10050/sgd/adamw-wd0-separatenone/erasure/p}{--}
\pndef{e10p/resnet18c10050/sgd/adamw-wd0-separatenone/erasure/wins}{0/5}
\pndef{e10p/resnet18c10050/sgd/adamw-wd0-separatezeros/erasure/ci}{[0.0, 0.0]}
\pndef{e10p/resnet18c10050/sgd/adamw-wd0-separatezeros/erasure/diff}{0.0}
\pndef{e10p/resnet18c10050/sgd/adamw-wd0-separatezeros/erasure/hw}{0.0}
\pndef{e10p/resnet18c10050/sgd/adamw-wd0-separatezeros/erasure/n}{5}
\pndef{e10p/resnet18c10050/sgd/adamw-wd0-separatezeros/erasure/p}{--}
\pndef{e10p/resnet18c10050/sgd/adamw-wd0-separatezeros/erasure/wins}{0/5}
\pndef{e10p/resnet18c10050/sgd/adamw-wd0-shared/erasure/ci}{[0.0, 0.0]}
\pndef{e10p/resnet18c10050/sgd/adamw-wd0-shared/erasure/diff}{0.0}
\pndef{e10p/resnet18c10050/sgd/adamw-wd0-shared/erasure/hw}{0.0}
\pndef{e10p/resnet18c10050/sgd/adamw-wd0-shared/erasure/n}{5}
\pndef{e10p/resnet18c10050/sgd/adamw-wd0-shared/erasure/p}{--}
\pndef{e10p/resnet18c10050/sgd/adamw-wd0-shared/erasure/wins}{0/5}
\pndef{e10p/resnet18c10050/sgd/adamw-wd0.0001-separatenone/erasure/ci}{[0.0, 0.0]}
\pndef{e10p/resnet18c10050/sgd/adamw-wd0.0001-separatenone/erasure/diff}{0.0}
\pndef{e10p/resnet18c10050/sgd/adamw-wd0.0001-separatenone/erasure/hw}{0.0}
\pndef{e10p/resnet18c10050/sgd/adamw-wd0.0001-separatenone/erasure/n}{5}
\pndef{e10p/resnet18c10050/sgd/adamw-wd0.0001-separatenone/erasure/p}{--}
\pndef{e10p/resnet18c10050/sgd/adamw-wd0.0001-separatenone/erasure/wins}{0/5}
\pndef{e10p/resnet18c10050/sgd/adamw-wd0.0001-separatezeros/erasure/ci}{[0.0, 0.0]}
\pndef{e10p/resnet18c10050/sgd/adamw-wd0.0001-separatezeros/erasure/diff}{0.0}
\pndef{e10p/resnet18c10050/sgd/adamw-wd0.0001-separatezeros/erasure/hw}{0.0}
\pndef{e10p/resnet18c10050/sgd/adamw-wd0.0001-separatezeros/erasure/n}{5}
\pndef{e10p/resnet18c10050/sgd/adamw-wd0.0001-separatezeros/erasure/p}{--}
\pndef{e10p/resnet18c10050/sgd/adamw-wd0.0001-separatezeros/erasure/wins}{0/5}
\pndef{e10p/resnet18c10050/sgd/adamw-wd0.0001-shared/erasure/ci}{[0.0, 0.0]}
\pndef{e10p/resnet18c10050/sgd/adamw-wd0.0001-shared/erasure/diff}{0.0}
\pndef{e10p/resnet18c10050/sgd/adamw-wd0.0001-shared/erasure/hw}{0.0}
\pndef{e10p/resnet18c10050/sgd/adamw-wd0.0001-shared/erasure/n}{5}
\pndef{e10p/resnet18c10050/sgd/adamw-wd0.0001-shared/erasure/p}{0.374}
\pndef{e10p/resnet18c10050/sgd/adamw-wd0.0001-shared/erasure/wins}{1/5}
\pndef{e10p/resnet18c10050/sgd/adamw-wd0.0005-separatenone/erasure/ci}{[0.0, 0.0]}
\pndef{e10p/resnet18c10050/sgd/adamw-wd0.0005-separatenone/erasure/diff}{0.0}
\pndef{e10p/resnet18c10050/sgd/adamw-wd0.0005-separatenone/erasure/hw}{0.0}
\pndef{e10p/resnet18c10050/sgd/adamw-wd0.0005-separatenone/erasure/n}{5}
\pndef{e10p/resnet18c10050/sgd/adamw-wd0.0005-separatenone/erasure/p}{--}
\pndef{e10p/resnet18c10050/sgd/adamw-wd0.0005-separatenone/erasure/wins}{0/5}
\pndef{e10p/resnet18c10050/sgd/adamw-wd0.0005-separatezeros/erasure/ci}{[0.0, 0.0]}
\pndef{e10p/resnet18c10050/sgd/adamw-wd0.0005-separatezeros/erasure/diff}{0.0}
\pndef{e10p/resnet18c10050/sgd/adamw-wd0.0005-separatezeros/erasure/hw}{0.0}
\pndef{e10p/resnet18c10050/sgd/adamw-wd0.0005-separatezeros/erasure/n}{5}
\pndef{e10p/resnet18c10050/sgd/adamw-wd0.0005-separatezeros/erasure/p}{--}
\pndef{e10p/resnet18c10050/sgd/adamw-wd0.0005-separatezeros/erasure/wins}{0/5}
\pndef{e10p/resnet18c10050/sgd/adamw-wd0.0005-shared/erasure/ci}{[0.0, 0.0]}
\pndef{e10p/resnet18c10050/sgd/adamw-wd0.0005-shared/erasure/diff}{0.0}
\pndef{e10p/resnet18c10050/sgd/adamw-wd0.0005-shared/erasure/hw}{0.0}
\pndef{e10p/resnet18c10050/sgd/adamw-wd0.0005-shared/erasure/n}{5}
\pndef{e10p/resnet18c10050/sgd/adamw-wd0.0005-shared/erasure/p}{--}
\pndef{e10p/resnet18c10050/sgd/adamw-wd0.0005-shared/erasure/wins}{0/5}
\pndef{e10p/resnet18c10050/sgd/sgd-wd0-separatenone/erasure/ci}{[0.0, 0.0]}
\pndef{e10p/resnet18c10050/sgd/sgd-wd0-separatenone/erasure/diff}{0.0}
\pndef{e10p/resnet18c10050/sgd/sgd-wd0-separatenone/erasure/hw}{0.0}
\pndef{e10p/resnet18c10050/sgd/sgd-wd0-separatenone/erasure/n}{5}
\pndef{e10p/resnet18c10050/sgd/sgd-wd0-separatenone/erasure/p}{--}
\pndef{e10p/resnet18c10050/sgd/sgd-wd0-separatenone/erasure/wins}{0/5}
\pndef{e10p/resnet18c10050/sgd/sgd-wd0-separatezeros/erasure/ci}{[0.0, 0.0]}
\pndef{e10p/resnet18c10050/sgd/sgd-wd0-separatezeros/erasure/diff}{0.0}
\pndef{e10p/resnet18c10050/sgd/sgd-wd0-separatezeros/erasure/hw}{0.0}
\pndef{e10p/resnet18c10050/sgd/sgd-wd0-separatezeros/erasure/n}{5}
\pndef{e10p/resnet18c10050/sgd/sgd-wd0-separatezeros/erasure/p}{--}
\pndef{e10p/resnet18c10050/sgd/sgd-wd0-separatezeros/erasure/wins}{0/5}
\pndef{e10p/resnet18c10050/sgd/sgd-wd0-shared/erasure/ci}{[0.0, 0.0]}
\pndef{e10p/resnet18c10050/sgd/sgd-wd0-shared/erasure/diff}{0.0}
\pndef{e10p/resnet18c10050/sgd/sgd-wd0-shared/erasure/hw}{0.0}
\pndef{e10p/resnet18c10050/sgd/sgd-wd0-shared/erasure/n}{5}
\pndef{e10p/resnet18c10050/sgd/sgd-wd0-shared/erasure/p}{--}
\pndef{e10p/resnet18c10050/sgd/sgd-wd0-shared/erasure/wins}{0/5}
\pndef{e10p/resnet18c10050/sgd/sgd-wd0.0001-separatenone/erasure/ci}{[0.0, 0.0]}
\pndef{e10p/resnet18c10050/sgd/sgd-wd0.0001-separatenone/erasure/diff}{0.0}
\pndef{e10p/resnet18c10050/sgd/sgd-wd0.0001-separatenone/erasure/hw}{0.0}
\pndef{e10p/resnet18c10050/sgd/sgd-wd0.0001-separatenone/erasure/n}{5}
\pndef{e10p/resnet18c10050/sgd/sgd-wd0.0001-separatenone/erasure/p}{--}
\pndef{e10p/resnet18c10050/sgd/sgd-wd0.0001-separatenone/erasure/wins}{0/5}
\pndef{e10p/resnet18c10050/sgd/sgd-wd0.0001-separatezeros/erasure/ci}{[0.0, 0.0]}
\pndef{e10p/resnet18c10050/sgd/sgd-wd0.0001-separatezeros/erasure/diff}{0.0}
\pndef{e10p/resnet18c10050/sgd/sgd-wd0.0001-separatezeros/erasure/hw}{0.0}
\pndef{e10p/resnet18c10050/sgd/sgd-wd0.0001-separatezeros/erasure/n}{5}
\pndef{e10p/resnet18c10050/sgd/sgd-wd0.0001-separatezeros/erasure/p}{--}
\pndef{e10p/resnet18c10050/sgd/sgd-wd0.0001-separatezeros/erasure/wins}{0/5}
\pndef{e10p/resnet18c10050/sgd/sgd-wd0.0001-shared/erasure/ci}{[0.0, 0.0]}
\pndef{e10p/resnet18c10050/sgd/sgd-wd0.0001-shared/erasure/diff}{0.0}
\pndef{e10p/resnet18c10050/sgd/sgd-wd0.0001-shared/erasure/hw}{0.0}
\pndef{e10p/resnet18c10050/sgd/sgd-wd0.0001-shared/erasure/n}{5}
\pndef{e10p/resnet18c10050/sgd/sgd-wd0.0001-shared/erasure/p}{--}
\pndef{e10p/resnet18c10050/sgd/sgd-wd0.0001-shared/erasure/wins}{0/5}
\pndef{e10p/resnet18c10050/sgd/sgd-wd0.0005-separatenone/erasure/ci}{[0.0, 0.0]}
\pndef{e10p/resnet18c10050/sgd/sgd-wd0.0005-separatenone/erasure/diff}{0.0}
\pndef{e10p/resnet18c10050/sgd/sgd-wd0.0005-separatenone/erasure/hw}{0.0}
\pndef{e10p/resnet18c10050/sgd/sgd-wd0.0005-separatenone/erasure/n}{5}
\pndef{e10p/resnet18c10050/sgd/sgd-wd0.0005-separatenone/erasure/p}{--}
\pndef{e10p/resnet18c10050/sgd/sgd-wd0.0005-separatenone/erasure/wins}{0/5}
\pndef{e10p/resnet18c10050/sgd/sgd-wd0.0005-separatezeros/erasure/ci}{[0.0, 0.0]}
\pndef{e10p/resnet18c10050/sgd/sgd-wd0.0005-separatezeros/erasure/diff}{0.0}
\pndef{e10p/resnet18c10050/sgd/sgd-wd0.0005-separatezeros/erasure/hw}{0.0}
\pndef{e10p/resnet18c10050/sgd/sgd-wd0.0005-separatezeros/erasure/n}{5}
\pndef{e10p/resnet18c10050/sgd/sgd-wd0.0005-separatezeros/erasure/p}{--}
\pndef{e10p/resnet18c10050/sgd/sgd-wd0.0005-separatezeros/erasure/wins}{0/5}
\pndef{e10p/resnet18c10050/sgd/sgd-wd0.0005-shared/erasure/ci}{[0.0, 0.0]}
\pndef{e10p/resnet18c10050/sgd/sgd-wd0.0005-shared/erasure/diff}{0.0}
\pndef{e10p/resnet18c10050/sgd/sgd-wd0.0005-shared/erasure/hw}{0.0}
\pndef{e10p/resnet18c10050/sgd/sgd-wd0.0005-shared/erasure/n}{5}
\pndef{e10p/resnet18c10050/sgd/sgd-wd0.0005-shared/erasure/p}{--}
\pndef{e10p/resnet18c10050/sgd/sgd-wd0.0005-shared/erasure/wins}{0/5}
\pndef{e10range/erasure/cells}{12}
\pndef{e10range/erasure/erasure/max}{48}
\pndef{e10range/erasure/erasure/min}{17}
\pndef{e10range/erasure/featureloss/max}{26}
\pndef{e10range/erasure/featureloss/min}{19}
\pndef{e10range/erasure/featurelossabs/max}{0.17}
\pndef{e10range/erasure/featurelossabs/min}{0.11}
\pndef{e10range/erasure/misfit/max}{55}
\pndef{e10range/erasure/misfit/min}{32}
\pndef{e10range/noerasure/cells}{69}
\pndef{e10range/noerasure/erasure/max}{0}
\pndef{e10range/noerasure/erasure/min}{-0}
\pndef{e10range/noerasure/featureloss/max}{40}
\pndef{e10range/noerasure/featureloss/min}{22}
\pndef{e10range/noerasure/featurelossabs/max}{0.17}
\pndef{e10range/noerasure/featurelossabs/min}{0.07}
\pndef{e10range/noerasure/misfit/max}{73}
\pndef{e10range/noerasure/misfit/min}{59}
\pndef{e12/layeredav/adaml20.0001/adam-wd0/bnactive}{1.07}
\pndef{e12/layeredav/adaml20.0001/adam-wd0/bnactivesd}{0.00}
\pndef{e12/layeredav/adaml20.0001/adam-wd0/bnimpsilent}{--}
\pndef{e12/layeredav/adaml20.0001/adam-wd0/bnimpsilentsd}{--}
\pndef{e12/layeredav/adaml20.0001/adam-wd0/bnsilent}{--}
\pndef{e12/layeredav/adaml20.0001/adam-wd0/bnsilentsd}{--}
\pndef{e12/layeredav/adaml20.0001/adam-wd0/fl}{13.9}
\pndef{e12/layeredav/adaml20.0001/adam-wd0/flsd}{0.8}
\pndef{e12/layeredav/adaml20.0001/adam-wd0/silent}{9}
\pndef{e12/layeredav/adaml20.0001/adam-wd0/silentsd}{0}
\pndef{e12/layeredav/adaml20.0001/adaml2-wd0.0001/bnactive}{0.98}
\pndef{e12/layeredav/adaml20.0001/adaml2-wd0.0001/bnactivesd}{0.00}
\pndef{e12/layeredav/adaml20.0001/adaml2-wd0.0001/bnimpsilent}{--}
\pndef{e12/layeredav/adaml20.0001/adaml2-wd0.0001/bnimpsilentsd}{--}
\pndef{e12/layeredav/adaml20.0001/adaml2-wd0.0001/bnsilent}{--}
\pndef{e12/layeredav/adaml20.0001/adaml2-wd0.0001/bnsilentsd}{--}
\pndef{e12/layeredav/adaml20.0001/adaml2-wd0.0001/fl}{14.4}
\pndef{e12/layeredav/adaml20.0001/adaml2-wd0.0001/flsd}{0.6}
\pndef{e12/layeredav/adaml20.0001/adaml2-wd0.0001/silent}{1}
\pndef{e12/layeredav/adaml20.0001/adaml2-wd0.0001/silentsd}{0}
\pndef{e12/layeredav/adaml20.0001/adaml2-wd0.0005/bnactive}{0.75}
\pndef{e12/layeredav/adaml20.0001/adaml2-wd0.0005/bnactivesd}{0.00}
\pndef{e12/layeredav/adaml20.0001/adaml2-wd0.0005/bnimpsilent}{--}
\pndef{e12/layeredav/adaml20.0001/adaml2-wd0.0005/bnimpsilentsd}{--}
\pndef{e12/layeredav/adaml20.0001/adaml2-wd0.0005/bnsilent}{--}
\pndef{e12/layeredav/adaml20.0001/adaml2-wd0.0005/bnsilentsd}{--}
\pndef{e12/layeredav/adaml20.0001/adaml2-wd0.0005/fl}{17.0}
\pndef{e12/layeredav/adaml20.0001/adaml2-wd0.0005/flsd}{0.5}
\pndef{e12/layeredav/adaml20.0001/adaml2-wd0.0005/silent}{1}
\pndef{e12/layeredav/adaml20.0001/adaml2-wd0.0005/silentsd}{0}
\pndef{e12/layeredav/adaml20.0001/adaml2-wd0.001/bnactive}{0.63}
\pndef{e12/layeredav/adaml20.0001/adaml2-wd0.001/bnactivesd}{0.00}
\pndef{e12/layeredav/adaml20.0001/adaml2-wd0.001/bnimpsilent}{0.35}
\pndef{e12/layeredav/adaml20.0001/adaml2-wd0.001/bnimpsilentsd}{0.01}
\pndef{e12/layeredav/adaml20.0001/adaml2-wd0.001/bnsilent}{0.35}
\pndef{e12/layeredav/adaml20.0001/adaml2-wd0.001/bnsilentsd}{0.01}
\pndef{e12/layeredav/adaml20.0001/adaml2-wd0.001/fl}{18.4}
\pndef{e12/layeredav/adaml20.0001/adaml2-wd0.001/flsd}{0.7}
\pndef{e12/layeredav/adaml20.0001/adaml2-wd0.001/silent}{1}
\pndef{e12/layeredav/adaml20.0001/adaml2-wd0.001/silentsd}{0}
\pndef{e12/layeredav/adaml20.0001/adaml2masked-wd0.0001/bnactive}{0.99}
\pndef{e12/layeredav/adaml20.0001/adaml2masked-wd0.0001/bnactivesd}{0.00}
\pndef{e12/layeredav/adaml20.0001/adaml2masked-wd0.0001/bnimpsilent}{--}
\pndef{e12/layeredav/adaml20.0001/adaml2masked-wd0.0001/bnimpsilentsd}{--}
\pndef{e12/layeredav/adaml20.0001/adaml2masked-wd0.0001/bnsilent}{--}
\pndef{e12/layeredav/adaml20.0001/adaml2masked-wd0.0001/bnsilentsd}{--}
\pndef{e12/layeredav/adaml20.0001/adaml2masked-wd0.0001/fl}{14.3}
\pndef{e12/layeredav/adaml20.0001/adaml2masked-wd0.0001/flsd}{0.8}
\pndef{e12/layeredav/adaml20.0001/adaml2masked-wd0.0001/silent}{1}
\pndef{e12/layeredav/adaml20.0001/adaml2masked-wd0.0001/silentsd}{0}
\pndef{e12/layeredav/adaml20.0001/adaml2masked-wd0.0005/bnactive}{0.82}
\pndef{e12/layeredav/adaml20.0001/adaml2masked-wd0.0005/bnactivesd}{0.00}
\pndef{e12/layeredav/adaml20.0001/adaml2masked-wd0.0005/bnimpsilent}{--}
\pndef{e12/layeredav/adaml20.0001/adaml2masked-wd0.0005/bnimpsilentsd}{--}
\pndef{e12/layeredav/adaml20.0001/adaml2masked-wd0.0005/bnsilent}{--}
\pndef{e12/layeredav/adaml20.0001/adaml2masked-wd0.0005/bnsilentsd}{--}
\pndef{e12/layeredav/adaml20.0001/adaml2masked-wd0.0005/fl}{16.2}
\pndef{e12/layeredav/adaml20.0001/adaml2masked-wd0.0005/flsd}{0.8}
\pndef{e12/layeredav/adaml20.0001/adaml2masked-wd0.0005/silent}{1}
\pndef{e12/layeredav/adaml20.0001/adaml2masked-wd0.0005/silentsd}{0}
\pndef{e12/layeredav/adaml20.0001/adaml2masked-wd0.001/bnactive}{0.74}
\pndef{e12/layeredav/adaml20.0001/adaml2masked-wd0.001/bnactivesd}{0.00}
\pndef{e12/layeredav/adaml20.0001/adaml2masked-wd0.001/bnimpsilent}{0.81}
\pndef{e12/layeredav/adaml20.0001/adaml2masked-wd0.001/bnimpsilentsd}{0.02}
\pndef{e12/layeredav/adaml20.0001/adaml2masked-wd0.001/bnsilent}{0.80}
\pndef{e12/layeredav/adaml20.0001/adaml2masked-wd0.001/bnsilentsd}{0.02}
\pndef{e12/layeredav/adaml20.0001/adaml2masked-wd0.001/fl}{17.6}
\pndef{e12/layeredav/adaml20.0001/adaml2masked-wd0.001/flsd}{0.3}
\pndef{e12/layeredav/adaml20.0001/adaml2masked-wd0.001/silent}{1}
\pndef{e12/layeredav/adaml20.0001/adaml2masked-wd0.001/silentsd}{0}
\pndef{e12/layeredav/adaml20.0001/adaml2silentonly-wd0.0001/bnactive}{1.06}
\pndef{e12/layeredav/adaml20.0001/adaml2silentonly-wd0.0001/bnactivesd}{0.00}
\pndef{e12/layeredav/adaml20.0001/adaml2silentonly-wd0.0001/bnimpsilent}{--}
\pndef{e12/layeredav/adaml20.0001/adaml2silentonly-wd0.0001/bnimpsilentsd}{--}
\pndef{e12/layeredav/adaml20.0001/adaml2silentonly-wd0.0001/bnsilent}{--}
\pndef{e12/layeredav/adaml20.0001/adaml2silentonly-wd0.0001/bnsilentsd}{--}
\pndef{e12/layeredav/adaml20.0001/adaml2silentonly-wd0.0001/fl}{13.8}
\pndef{e12/layeredav/adaml20.0001/adaml2silentonly-wd0.0001/flsd}{0.9}
\pndef{e12/layeredav/adaml20.0001/adaml2silentonly-wd0.0001/silent}{2}
\pndef{e12/layeredav/adaml20.0001/adaml2silentonly-wd0.0001/silentsd}{0}
\pndef{e12/layeredav/adaml20.0001/adaml2silentonly-wd0.0005/bnactive}{0.94}
\pndef{e12/layeredav/adaml20.0001/adaml2silentonly-wd0.0005/bnactivesd}{0.00}
\pndef{e12/layeredav/adaml20.0001/adaml2silentonly-wd0.0005/bnimpsilent}{--}
\pndef{e12/layeredav/adaml20.0001/adaml2silentonly-wd0.0005/bnimpsilentsd}{--}
\pndef{e12/layeredav/adaml20.0001/adaml2silentonly-wd0.0005/bnsilent}{--}
\pndef{e12/layeredav/adaml20.0001/adaml2silentonly-wd0.0005/bnsilentsd}{--}
\pndef{e12/layeredav/adaml20.0001/adaml2silentonly-wd0.0005/fl}{14.2}
\pndef{e12/layeredav/adaml20.0001/adaml2silentonly-wd0.0005/flsd}{0.4}
\pndef{e12/layeredav/adaml20.0001/adaml2silentonly-wd0.0005/silent}{5}
\pndef{e12/layeredav/adaml20.0001/adaml2silentonly-wd0.0005/silentsd}{0}
\pndef{e12/layeredav/adaml20.0001/adaml2silentonly-wd0.001/bnactive}{0.84}
\pndef{e12/layeredav/adaml20.0001/adaml2silentonly-wd0.001/bnactivesd}{0.00}
\pndef{e12/layeredav/adaml20.0001/adaml2silentonly-wd0.001/bnimpsilent}{0.52}
\pndef{e12/layeredav/adaml20.0001/adaml2silentonly-wd0.001/bnimpsilentsd}{0.00}
\pndef{e12/layeredav/adaml20.0001/adaml2silentonly-wd0.001/bnsilent}{0.52}
\pndef{e12/layeredav/adaml20.0001/adaml2silentonly-wd0.001/bnsilentsd}{0.01}
\pndef{e12/layeredav/adaml20.0001/adaml2silentonly-wd0.001/fl}{14.9}
\pndef{e12/layeredav/adaml20.0001/adaml2silentonly-wd0.001/flsd}{0.5}
\pndef{e12/layeredav/adaml20.0001/adaml2silentonly-wd0.001/silent}{6}
\pndef{e12/layeredav/adaml20.0001/adaml2silentonly-wd0.001/silentsd}{0}
\pndef{e12/layeredav/adaml20.0001/adamw-wd0.0001/bnactive}{1.07}
\pndef{e12/layeredav/adaml20.0001/adamw-wd0.0001/bnactivesd}{0.00}
\pndef{e12/layeredav/adaml20.0001/adamw-wd0.0001/bnimpsilent}{--}
\pndef{e12/layeredav/adaml20.0001/adamw-wd0.0001/bnimpsilentsd}{--}
\pndef{e12/layeredav/adaml20.0001/adamw-wd0.0001/bnsilent}{--}
\pndef{e12/layeredav/adaml20.0001/adamw-wd0.0001/bnsilentsd}{--}
\pndef{e12/layeredav/adaml20.0001/adamw-wd0.0001/fl}{14.0}
\pndef{e12/layeredav/adaml20.0001/adamw-wd0.0001/flsd}{0.9}
\pndef{e12/layeredav/adaml20.0001/adamw-wd0.0001/silent}{2}
\pndef{e12/layeredav/adaml20.0001/adamw-wd0.0001/silentsd}{0}
\pndef{e12/layeredav/adaml20.0001/adamw-wd0.0005/bnactive}{1.07}
\pndef{e12/layeredav/adaml20.0001/adamw-wd0.0005/bnactivesd}{0.00}
\pndef{e12/layeredav/adaml20.0001/adamw-wd0.0005/bnimpsilent}{--}
\pndef{e12/layeredav/adaml20.0001/adamw-wd0.0005/bnimpsilentsd}{--}
\pndef{e12/layeredav/adaml20.0001/adamw-wd0.0005/bnsilent}{--}
\pndef{e12/layeredav/adaml20.0001/adamw-wd0.0005/bnsilentsd}{--}
\pndef{e12/layeredav/adaml20.0001/adamw-wd0.0005/fl}{13.9}
\pndef{e12/layeredav/adaml20.0001/adamw-wd0.0005/flsd}{1.0}
\pndef{e12/layeredav/adaml20.0001/adamw-wd0.0005/silent}{9}
\pndef{e12/layeredav/adaml20.0001/adamw-wd0.0005/silentsd}{0}
\pndef{e12/layeredav/adaml20.0001/adamw-wd0.001/bnactive}{1.05}
\pndef{e12/layeredav/adaml20.0001/adamw-wd0.001/bnactivesd}{0.00}
\pndef{e12/layeredav/adaml20.0001/adamw-wd0.001/bnimpsilent}{1.15}
\pndef{e12/layeredav/adaml20.0001/adamw-wd0.001/bnimpsilentsd}{0.01}
\pndef{e12/layeredav/adaml20.0001/adamw-wd0.001/bnsilent}{1.16}
\pndef{e12/layeredav/adaml20.0001/adamw-wd0.001/bnsilentsd}{0.00}
\pndef{e12/layeredav/adaml20.0001/adamw-wd0.001/fl}{13.7}
\pndef{e12/layeredav/adaml20.0001/adamw-wd0.001/flsd}{0.9}
\pndef{e12/layeredav/adaml20.0001/adamw-wd0.001/silent}{17}
\pndef{e12/layeredav/adaml20.0001/adamw-wd0.001/silentsd}{0}
\pndef{e12/layeredav/adaml20.0001/adamw-wd0.01/bnactive}{0.96}
\pndef{e12/layeredav/adaml20.0001/adamw-wd0.01/bnactivesd}{0.00}
\pndef{e12/layeredav/adaml20.0001/adamw-wd0.01/bnimpsilent}{1.07}
\pndef{e12/layeredav/adaml20.0001/adamw-wd0.01/bnimpsilentsd}{0.01}
\pndef{e12/layeredav/adaml20.0001/adamw-wd0.01/bnsilent}{1.08}
\pndef{e12/layeredav/adaml20.0001/adamw-wd0.01/bnsilentsd}{0.00}
\pndef{e12/layeredav/adaml20.0001/adamw-wd0.01/fl}{13.9}
\pndef{e12/layeredav/adaml20.0001/adamw-wd0.01/flsd}{0.7}
\pndef{e12/layeredav/adaml20.0001/adamw-wd0.01/silent}{64}
\pndef{e12/layeredav/adaml20.0001/adamw-wd0.01/silentsd}{0}
\pndef{e12/layeredav/adaml20.0001/adamw-wd0.05/bnactive}{--}
\pndef{e12/layeredav/adaml20.0001/adamw-wd0.05/bnactivesd}{--}
\pndef{e12/layeredav/adaml20.0001/adamw-wd0.05/bnimpsilent}{0.99}
\pndef{e12/layeredav/adaml20.0001/adamw-wd0.05/bnimpsilentsd}{0.00}
\pndef{e12/layeredav/adaml20.0001/adamw-wd0.05/bnsilent}{0.99}
\pndef{e12/layeredav/adaml20.0001/adamw-wd0.05/bnsilentsd}{0.00}
\pndef{e12/layeredav/adaml20.0001/adamw-wd0.05/fl}{14.2}
\pndef{e12/layeredav/adaml20.0001/adamw-wd0.05/flsd}{0.7}
\pndef{e12/layeredav/adaml20.0001/adamw-wd0.05/silent}{86}
\pndef{e12/layeredav/adaml20.0001/adamw-wd0.05/silentsd}{0}
\pndef{e12/layeredav/adaml20.0001/adamw-wd0.1/bnactive}{--}
\pndef{e12/layeredav/adaml20.0001/adamw-wd0.1/bnactivesd}{--}
\pndef{e12/layeredav/adaml20.0001/adamw-wd0.1/bnimpsilent}{0.92}
\pndef{e12/layeredav/adaml20.0001/adamw-wd0.1/bnimpsilentsd}{0.00}
\pndef{e12/layeredav/adaml20.0001/adamw-wd0.1/bnsilent}{0.92}
\pndef{e12/layeredav/adaml20.0001/adamw-wd0.1/bnsilentsd}{0.00}
\pndef{e12/layeredav/adaml20.0001/adamw-wd0.1/fl}{14.3}
\pndef{e12/layeredav/adaml20.0001/adamw-wd0.1/flsd}{1.1}
\pndef{e12/layeredav/adaml20.0001/adamw-wd0.1/silent}{91}
\pndef{e12/layeredav/adaml20.0001/adamw-wd0.1/silentsd}{0}
\pndef{e12/layeredav/adaml20.0001/deep}{block3}
\pndef{e12/layeredav/adaml20.0001/n}{5}
\pndef{e12/layeredav/adaml20.001/adam-wd0/bnactive}{1.20}
\pndef{e12/layeredav/adaml20.001/adam-wd0/bnactivesd}{0.01}
\pndef{e12/layeredav/adaml20.001/adam-wd0/bnimpsilent}{--}
\pndef{e12/layeredav/adaml20.001/adam-wd0/bnimpsilentsd}{--}
\pndef{e12/layeredav/adaml20.001/adam-wd0/bnsilent}{--}
\pndef{e12/layeredav/adaml20.001/adam-wd0/bnsilentsd}{--}
\pndef{e12/layeredav/adaml20.001/adam-wd0/fl}{17.4}
\pndef{e12/layeredav/adaml20.001/adam-wd0/flsd}{0.4}
\pndef{e12/layeredav/adaml20.001/adam-wd0/silent}{9}
\pndef{e12/layeredav/adaml20.001/adam-wd0/silentsd}{0}
\pndef{e12/layeredav/adaml20.001/adaml2-wd0.001/bnactive}{0.79}
\pndef{e12/layeredav/adaml20.001/adaml2-wd0.001/bnactivesd}{0.00}
\pndef{e12/layeredav/adaml20.001/adaml2-wd0.001/bnimpsilent}{--}
\pndef{e12/layeredav/adaml20.001/adaml2-wd0.001/bnimpsilentsd}{--}
\pndef{e12/layeredav/adaml20.001/adaml2-wd0.001/bnsilent}{--}
\pndef{e12/layeredav/adaml20.001/adaml2-wd0.001/bnsilentsd}{--}
\pndef{e12/layeredav/adaml20.001/adaml2-wd0.001/fl}{21.1}
\pndef{e12/layeredav/adaml20.001/adaml2-wd0.001/flsd}{0.9}
\pndef{e12/layeredav/adaml20.001/adaml2-wd0.001/silent}{2}
\pndef{e12/layeredav/adaml20.001/adaml2-wd0.001/silentsd}{1}
\pndef{e12/layeredav/adaml20.001/adaml2masked-wd0.001/bnactive}{0.85}
\pndef{e12/layeredav/adaml20.001/adaml2masked-wd0.001/bnactivesd}{0.00}
\pndef{e12/layeredav/adaml20.001/adaml2masked-wd0.001/bnimpsilent}{--}
\pndef{e12/layeredav/adaml20.001/adaml2masked-wd0.001/bnimpsilentsd}{--}
\pndef{e12/layeredav/adaml20.001/adaml2masked-wd0.001/bnsilent}{--}
\pndef{e12/layeredav/adaml20.001/adaml2masked-wd0.001/bnsilentsd}{--}
\pndef{e12/layeredav/adaml20.001/adaml2masked-wd0.001/fl}{20.5}
\pndef{e12/layeredav/adaml20.001/adaml2masked-wd0.001/flsd}{0.6}
\pndef{e12/layeredav/adaml20.001/adaml2masked-wd0.001/silent}{2}
\pndef{e12/layeredav/adaml20.001/adaml2masked-wd0.001/silentsd}{1}
\pndef{e12/layeredav/adaml20.001/adaml2silentonly-wd0.001/bnactive}{1.03}
\pndef{e12/layeredav/adaml20.001/adaml2silentonly-wd0.001/bnactivesd}{0.01}
\pndef{e12/layeredav/adaml20.001/adaml2silentonly-wd0.001/bnimpsilent}{--}
\pndef{e12/layeredav/adaml20.001/adaml2silentonly-wd0.001/bnimpsilentsd}{--}
\pndef{e12/layeredav/adaml20.001/adaml2silentonly-wd0.001/bnsilent}{--}
\pndef{e12/layeredav/adaml20.001/adaml2silentonly-wd0.001/bnsilentsd}{--}
\pndef{e12/layeredav/adaml20.001/adaml2silentonly-wd0.001/fl}{17.9}
\pndef{e12/layeredav/adaml20.001/adaml2silentonly-wd0.001/flsd}{0.7}
\pndef{e12/layeredav/adaml20.001/adaml2silentonly-wd0.001/silent}{7}
\pndef{e12/layeredav/adaml20.001/adaml2silentonly-wd0.001/silentsd}{0}
\pndef{e12/layeredav/adaml20.001/adamw-wd0.05/bnactive}{0.86}
\pndef{e12/layeredav/adaml20.001/adamw-wd0.05/bnactivesd}{0.01}
\pndef{e12/layeredav/adaml20.001/adamw-wd0.05/bnimpsilent}{1.12}
\pndef{e12/layeredav/adaml20.001/adamw-wd0.05/bnimpsilentsd}{0.01}
\pndef{e12/layeredav/adaml20.001/adamw-wd0.05/bnsilent}{1.16}
\pndef{e12/layeredav/adaml20.001/adamw-wd0.05/bnsilentsd}{0.01}
\pndef{e12/layeredav/adaml20.001/adamw-wd0.05/fl}{17.7}
\pndef{e12/layeredav/adaml20.001/adamw-wd0.05/flsd}{0.7}
\pndef{e12/layeredav/adaml20.001/adamw-wd0.05/silent}{83}
\pndef{e12/layeredav/adaml20.001/adamw-wd0.05/silentsd}{0}
\pndef{e12/layeredav/adaml20.001/deep}{block3}
\pndef{e12/layeredav/adaml20.001/n}{5}
\pndef{e12/resnet18c10050/adaml20.0005/adam-wd0/bnactive}{90.61}
\pndef{e12/resnet18c10050/adaml20.0005/adam-wd0/bnactivesd}{145.17}
\pndef{e12/resnet18c10050/adaml20.0005/adam-wd0/bnimpsilent}{0.99}
\pndef{e12/resnet18c10050/adaml20.0005/adam-wd0/bnimpsilentsd}{0.01}
\pndef{e12/resnet18c10050/adaml20.0005/adam-wd0/bnsilent}{0.98}
\pndef{e12/resnet18c10050/adaml20.0005/adam-wd0/bnsilentsd}{0.01}
\pndef{e12/resnet18c10050/adaml20.0005/adam-wd0/fl}{17.9}
\pndef{e12/resnet18c10050/adaml20.0005/adam-wd0/flsd}{1.4}
\pndef{e12/resnet18c10050/adaml20.0005/adam-wd0/silent}{84}
\pndef{e12/resnet18c10050/adaml20.0005/adam-wd0/silentsd}{3}
\pndef{e12/resnet18c10050/adaml20.0005/adaml2-wd0.0005/bnactive}{1.64}
\pndef{e12/resnet18c10050/adaml20.0005/adaml2-wd0.0005/bnactivesd}{0.88}
\pndef{e12/resnet18c10050/adaml20.0005/adaml2-wd0.0005/bnimpsilent}{0.00}
\pndef{e12/resnet18c10050/adaml20.0005/adaml2-wd0.0005/bnimpsilentsd}{0.00}
\pndef{e12/resnet18c10050/adaml20.0005/adaml2-wd0.0005/bnsilent}{0.00}
\pndef{e12/resnet18c10050/adaml20.0005/adaml2-wd0.0005/bnsilentsd}{0.00}
\pndef{e12/resnet18c10050/adaml20.0005/adaml2-wd0.0005/fl}{23.0}
\pndef{e12/resnet18c10050/adaml20.0005/adaml2-wd0.0005/flsd}{1.4}
\pndef{e12/resnet18c10050/adaml20.0005/adaml2-wd0.0005/silent}{87}
\pndef{e12/resnet18c10050/adaml20.0005/adaml2-wd0.0005/silentsd}{2}
\pndef{e12/resnet18c10050/adaml20.0005/adaml2masked-wd0.0005/bnactive}{16.79}
\pndef{e12/resnet18c10050/adaml20.0005/adaml2masked-wd0.0005/bnactivesd}{31.59}
\pndef{e12/resnet18c10050/adaml20.0005/adaml2masked-wd0.0005/bnimpsilent}{0.99}
\pndef{e12/resnet18c10050/adaml20.0005/adaml2masked-wd0.0005/bnimpsilentsd}{0.01}
\pndef{e12/resnet18c10050/adaml20.0005/adaml2masked-wd0.0005/bnsilent}{0.97}
\pndef{e12/resnet18c10050/adaml20.0005/adaml2masked-wd0.0005/bnsilentsd}{0.02}
\pndef{e12/resnet18c10050/adaml20.0005/adaml2masked-wd0.0005/fl}{22.3}
\pndef{e12/resnet18c10050/adaml20.0005/adaml2masked-wd0.0005/flsd}{1.8}
\pndef{e12/resnet18c10050/adaml20.0005/adaml2masked-wd0.0005/silent}{85}
\pndef{e12/resnet18c10050/adaml20.0005/adaml2masked-wd0.0005/silentsd}{2}
\pndef{e12/resnet18c10050/adaml20.0005/adaml2silentonly-wd0.0005/bnactive}{1.18}
\pndef{e12/resnet18c10050/adaml20.0005/adaml2silentonly-wd0.0005/bnactivesd}{0.29}
\pndef{e12/resnet18c10050/adaml20.0005/adaml2silentonly-wd0.0005/bnimpsilent}{0.00}
\pndef{e12/resnet18c10050/adaml20.0005/adaml2silentonly-wd0.0005/bnimpsilentsd}{--}
\pndef{e12/resnet18c10050/adaml20.0005/adaml2silentonly-wd0.0005/bnsilent}{0.00}
\pndef{e12/resnet18c10050/adaml20.0005/adaml2silentonly-wd0.0005/bnsilentsd}{0.00}
\pndef{e12/resnet18c10050/adaml20.0005/adaml2silentonly-wd0.0005/fl}{19.4}
\pndef{e12/resnet18c10050/adaml20.0005/adaml2silentonly-wd0.0005/flsd}{1.0}
\pndef{e12/resnet18c10050/adaml20.0005/adaml2silentonly-wd0.0005/silent}{83}
\pndef{e12/resnet18c10050/adaml20.0005/adaml2silentonly-wd0.0005/silentsd}{3}
\pndef{e12/resnet18c10050/adaml20.0005/adamw-wd0.05/bnactive}{255.52}
\pndef{e12/resnet18c10050/adaml20.0005/adamw-wd0.05/bnactivesd}{401.00}
\pndef{e12/resnet18c10050/adaml20.0005/adamw-wd0.05/bnimpsilent}{1.20}
\pndef{e12/resnet18c10050/adaml20.0005/adamw-wd0.05/bnimpsilentsd}{0.02}
\pndef{e12/resnet18c10050/adaml20.0005/adamw-wd0.05/bnsilent}{1.32}
\pndef{e12/resnet18c10050/adaml20.0005/adamw-wd0.05/bnsilentsd}{0.06}
\pndef{e12/resnet18c10050/adaml20.0005/adamw-wd0.05/fl}{17.6}
\pndef{e12/resnet18c10050/adaml20.0005/adamw-wd0.05/flsd}{1.6}
\pndef{e12/resnet18c10050/adaml20.0005/adamw-wd0.05/silent}{99}
\pndef{e12/resnet18c10050/adaml20.0005/adamw-wd0.05/silentsd}{0}
\pndef{e12/resnet18c10050/adaml20.0005/deep}{layer4}
\pndef{e12/resnet18c10050/adaml20.0005/n}{5}
\pndef{e12/resnet18c10050/adaml20.001/adam-wd0/bnactive}{709.67}
\pndef{e12/resnet18c10050/adaml20.001/adam-wd0/bnactivesd}{1031.77}
\pndef{e12/resnet18c10050/adaml20.001/adam-wd0/bnimpsilent}{1.00}
\pndef{e12/resnet18c10050/adaml20.001/adam-wd0/bnimpsilentsd}{0.00}
\pndef{e12/resnet18c10050/adaml20.001/adam-wd0/bnsilent}{1.01}
\pndef{e12/resnet18c10050/adaml20.001/adam-wd0/bnsilentsd}{0.01}
\pndef{e12/resnet18c10050/adaml20.001/adam-wd0/fl}{14.8}
\pndef{e12/resnet18c10050/adaml20.001/adam-wd0/flsd}{2.0}
\pndef{e12/resnet18c10050/adaml20.001/adam-wd0/silent}{90}
\pndef{e12/resnet18c10050/adaml20.001/adam-wd0/silentsd}{1}
\pndef{e12/resnet18c10050/adaml20.001/adaml2-wd0.001/bnactive}{264.43}
\pndef{e12/resnet18c10050/adaml20.001/adaml2-wd0.001/bnactivesd}{429.57}
\pndef{e12/resnet18c10050/adaml20.001/adaml2-wd0.001/bnimpsilent}{0.24}
\pndef{e12/resnet18c10050/adaml20.001/adaml2-wd0.001/bnimpsilentsd}{0.28}
\pndef{e12/resnet18c10050/adaml20.001/adaml2-wd0.001/bnsilent}{0.04}
\pndef{e12/resnet18c10050/adaml20.001/adaml2-wd0.001/bnsilentsd}{0.06}
\pndef{e12/resnet18c10050/adaml20.001/adaml2-wd0.001/fl}{21.7}
\pndef{e12/resnet18c10050/adaml20.001/adaml2-wd0.001/flsd}{1.1}
\pndef{e12/resnet18c10050/adaml20.001/adaml2-wd0.001/silent}{92}
\pndef{e12/resnet18c10050/adaml20.001/adaml2-wd0.001/silentsd}{1}
\pndef{e12/resnet18c10050/adaml20.001/adaml2masked-wd0.001/bnactive}{585.79}
\pndef{e12/resnet18c10050/adaml20.001/adaml2masked-wd0.001/bnactivesd}{628.02}
\pndef{e12/resnet18c10050/adaml20.001/adaml2masked-wd0.001/bnimpsilent}{1.10}
\pndef{e12/resnet18c10050/adaml20.001/adaml2masked-wd0.001/bnimpsilentsd}{0.21}
\pndef{e12/resnet18c10050/adaml20.001/adaml2masked-wd0.001/bnsilent}{1.16}
\pndef{e12/resnet18c10050/adaml20.001/adaml2masked-wd0.001/bnsilentsd}{0.36}
\pndef{e12/resnet18c10050/adaml20.001/adaml2masked-wd0.001/fl}{18.2}
\pndef{e12/resnet18c10050/adaml20.001/adaml2masked-wd0.001/flsd}{2.2}
\pndef{e12/resnet18c10050/adaml20.001/adaml2masked-wd0.001/silent}{91}
\pndef{e12/resnet18c10050/adaml20.001/adaml2masked-wd0.001/silentsd}{1}
\pndef{e12/resnet18c10050/adaml20.001/adaml2silentonly-wd0.001/bnactive}{273.75}
\pndef{e12/resnet18c10050/adaml20.001/adaml2silentonly-wd0.001/bnactivesd}{382.95}
\pndef{e12/resnet18c10050/adaml20.001/adaml2silentonly-wd0.001/bnimpsilent}{0.46}
\pndef{e12/resnet18c10050/adaml20.001/adaml2silentonly-wd0.001/bnimpsilentsd}{0.26}
\pndef{e12/resnet18c10050/adaml20.001/adaml2silentonly-wd0.001/bnsilent}{0.20}
\pndef{e12/resnet18c10050/adaml20.001/adaml2silentonly-wd0.001/bnsilentsd}{0.11}
\pndef{e12/resnet18c10050/adaml20.001/adaml2silentonly-wd0.001/fl}{18.4}
\pndef{e12/resnet18c10050/adaml20.001/adaml2silentonly-wd0.001/flsd}{1.2}
\pndef{e12/resnet18c10050/adaml20.001/adaml2silentonly-wd0.001/silent}{88}
\pndef{e12/resnet18c10050/adaml20.001/adaml2silentonly-wd0.001/silentsd}{2}
\pndef{e12/resnet18c10050/adaml20.001/adamw-wd0.05/bnactive}{2955.53}
\pndef{e12/resnet18c10050/adaml20.001/adamw-wd0.05/bnactivesd}{4150.85}
\pndef{e12/resnet18c10050/adaml20.001/adamw-wd0.05/bnimpsilent}{1.20}
\pndef{e12/resnet18c10050/adaml20.001/adamw-wd0.05/bnimpsilentsd}{0.03}
\pndef{e12/resnet18c10050/adaml20.001/adamw-wd0.05/bnsilent}{1.52}
\pndef{e12/resnet18c10050/adaml20.001/adamw-wd0.05/bnsilentsd}{0.04}
\pndef{e12/resnet18c10050/adaml20.001/adamw-wd0.05/fl}{14.9}
\pndef{e12/resnet18c10050/adaml20.001/adamw-wd0.05/flsd}{1.3}
\pndef{e12/resnet18c10050/adaml20.001/adamw-wd0.05/silent}{99}
\pndef{e12/resnet18c10050/adaml20.001/adamw-wd0.05/silentsd}{0}
\pndef{e12/resnet18c10050/adaml20.001/deep}{layer4}
\pndef{e12/resnet18c10050/adaml20.001/n}{5}
\pndef{e12/resnet18c10050/sgd0.0001/adam-wd0/bnactive}{1.01}
\pndef{e12/resnet18c10050/sgd0.0001/adam-wd0/bnactivesd}{0.00}
\pndef{e12/resnet18c10050/sgd0.0001/adam-wd0/bnimpsilent}{1.04}
\pndef{e12/resnet18c10050/sgd0.0001/adam-wd0/bnimpsilentsd}{0.00}
\pndef{e12/resnet18c10050/sgd0.0001/adam-wd0/bnsilent}{1.04}
\pndef{e12/resnet18c10050/sgd0.0001/adam-wd0/bnsilentsd}{0.00}
\pndef{e12/resnet18c10050/sgd0.0001/adam-wd0/fl}{11.1}
\pndef{e12/resnet18c10050/sgd0.0001/adam-wd0/flsd}{0.9}
\pndef{e12/resnet18c10050/sgd0.0001/adam-wd0/silent}{34}
\pndef{e12/resnet18c10050/sgd0.0001/adam-wd0/silentsd}{1}
\pndef{e12/resnet18c10050/sgd0.0001/adaml2-wd0.0001/bnactive}{0.68}
\pndef{e12/resnet18c10050/sgd0.0001/adaml2-wd0.0001/bnactivesd}{0.01}
\pndef{e12/resnet18c10050/sgd0.0001/adaml2-wd0.0001/bnimpsilent}{0.09}
\pndef{e12/resnet18c10050/sgd0.0001/adaml2-wd0.0001/bnimpsilentsd}{0.02}
\pndef{e12/resnet18c10050/sgd0.0001/adaml2-wd0.0001/bnsilent}{0.08}
\pndef{e12/resnet18c10050/sgd0.0001/adaml2-wd0.0001/bnsilentsd}{0.00}
\pndef{e12/resnet18c10050/sgd0.0001/adaml2-wd0.0001/fl}{13.3}
\pndef{e12/resnet18c10050/sgd0.0001/adaml2-wd0.0001/flsd}{1.1}
\pndef{e12/resnet18c10050/sgd0.0001/adaml2-wd0.0001/silent}{1}
\pndef{e12/resnet18c10050/sgd0.0001/adaml2-wd0.0001/silentsd}{0}
\pndef{e12/resnet18c10050/sgd0.0001/adaml2-wd0.0002/bnactive}{0.53}
\pndef{e12/resnet18c10050/sgd0.0001/adaml2-wd0.0002/bnactivesd}{0.01}
\pndef{e12/resnet18c10050/sgd0.0001/adaml2-wd0.0002/bnimpsilent}{0.06}
\pndef{e12/resnet18c10050/sgd0.0001/adaml2-wd0.0002/bnimpsilentsd}{0.01}
\pndef{e12/resnet18c10050/sgd0.0001/adaml2-wd0.0002/bnsilent}{0.05}
\pndef{e12/resnet18c10050/sgd0.0001/adaml2-wd0.0002/bnsilentsd}{0.00}
\pndef{e12/resnet18c10050/sgd0.0001/adaml2-wd0.0002/fl}{14.5}
\pndef{e12/resnet18c10050/sgd0.0001/adaml2-wd0.0002/flsd}{0.8}
\pndef{e12/resnet18c10050/sgd0.0001/adaml2-wd0.0002/silent}{2}
\pndef{e12/resnet18c10050/sgd0.0001/adaml2-wd0.0002/silentsd}{0}
\pndef{e12/resnet18c10050/sgd0.0001/adaml2-wd0.0003/bnactive}{0.45}
\pndef{e12/resnet18c10050/sgd0.0001/adaml2-wd0.0003/bnactivesd}{0.01}
\pndef{e12/resnet18c10050/sgd0.0001/adaml2-wd0.0003/bnimpsilent}{0.05}
\pndef{e12/resnet18c10050/sgd0.0001/adaml2-wd0.0003/bnimpsilentsd}{0.00}
\pndef{e12/resnet18c10050/sgd0.0001/adaml2-wd0.0003/bnsilent}{0.04}
\pndef{e12/resnet18c10050/sgd0.0001/adaml2-wd0.0003/bnsilentsd}{0.00}
\pndef{e12/resnet18c10050/sgd0.0001/adaml2-wd0.0003/fl}{16.0}
\pndef{e12/resnet18c10050/sgd0.0001/adaml2-wd0.0003/flsd}{0.9}
\pndef{e12/resnet18c10050/sgd0.0001/adaml2-wd0.0003/silent}{7}
\pndef{e12/resnet18c10050/sgd0.0001/adaml2-wd0.0003/silentsd}{1}
\pndef{e12/resnet18c10050/sgd0.0001/adaml2-wd0.0005/bnactive}{0.36}
\pndef{e12/resnet18c10050/sgd0.0001/adaml2-wd0.0005/bnactivesd}{0.01}
\pndef{e12/resnet18c10050/sgd0.0001/adaml2-wd0.0005/bnimpsilent}{0.12}
\pndef{e12/resnet18c10050/sgd0.0001/adaml2-wd0.0005/bnimpsilentsd}{0.01}
\pndef{e12/resnet18c10050/sgd0.0001/adaml2-wd0.0005/bnsilent}{0.11}
\pndef{e12/resnet18c10050/sgd0.0001/adaml2-wd0.0005/bnsilentsd}{0.01}
\pndef{e12/resnet18c10050/sgd0.0001/adaml2-wd0.0005/fl}{17.1}
\pndef{e12/resnet18c10050/sgd0.0001/adaml2-wd0.0005/flsd}{1.0}
\pndef{e12/resnet18c10050/sgd0.0001/adaml2-wd0.0005/silent}{18}
\pndef{e12/resnet18c10050/sgd0.0001/adaml2-wd0.0005/silentsd}{1}
\pndef{e12/resnet18c10050/sgd0.0001/adaml2-wd0.001/bnactive}{0.26}
\pndef{e12/resnet18c10050/sgd0.0001/adaml2-wd0.001/bnactivesd}{0.01}
\pndef{e12/resnet18c10050/sgd0.0001/adaml2-wd0.001/bnimpsilent}{0.14}
\pndef{e12/resnet18c10050/sgd0.0001/adaml2-wd0.001/bnimpsilentsd}{0.00}
\pndef{e12/resnet18c10050/sgd0.0001/adaml2-wd0.001/bnsilent}{0.12}
\pndef{e12/resnet18c10050/sgd0.0001/adaml2-wd0.001/bnsilentsd}{0.00}
\pndef{e12/resnet18c10050/sgd0.0001/adaml2-wd0.001/fl}{19.1}
\pndef{e12/resnet18c10050/sgd0.0001/adaml2-wd0.001/flsd}{0.9}
\pndef{e12/resnet18c10050/sgd0.0001/adaml2-wd0.001/silent}{38}
\pndef{e12/resnet18c10050/sgd0.0001/adaml2-wd0.001/silentsd}{1}
\pndef{e12/resnet18c10050/sgd0.0001/adaml2masked-wd0.0001/bnactive}{0.72}
\pndef{e12/resnet18c10050/sgd0.0001/adaml2masked-wd0.0001/bnactivesd}{0.01}
\pndef{e12/resnet18c10050/sgd0.0001/adaml2masked-wd0.0001/bnimpsilent}{0.42}
\pndef{e12/resnet18c10050/sgd0.0001/adaml2masked-wd0.0001/bnimpsilentsd}{0.01}
\pndef{e12/resnet18c10050/sgd0.0001/adaml2masked-wd0.0001/bnsilent}{0.40}
\pndef{e12/resnet18c10050/sgd0.0001/adaml2masked-wd0.0001/bnsilentsd}{0.00}
\pndef{e12/resnet18c10050/sgd0.0001/adaml2masked-wd0.0001/fl}{13.5}
\pndef{e12/resnet18c10050/sgd0.0001/adaml2masked-wd0.0001/flsd}{0.6}
\pndef{e12/resnet18c10050/sgd0.0001/adaml2masked-wd0.0001/silent}{1}
\pndef{e12/resnet18c10050/sgd0.0001/adaml2masked-wd0.0001/silentsd}{0}
\pndef{e12/resnet18c10050/sgd0.0001/adaml2masked-wd0.0002/bnactive}{0.59}
\pndef{e12/resnet18c10050/sgd0.0001/adaml2masked-wd0.0002/bnactivesd}{0.01}
\pndef{e12/resnet18c10050/sgd0.0001/adaml2masked-wd0.0002/bnimpsilent}{0.42}
\pndef{e12/resnet18c10050/sgd0.0001/adaml2masked-wd0.0002/bnimpsilentsd}{0.02}
\pndef{e12/resnet18c10050/sgd0.0001/adaml2masked-wd0.0002/bnsilent}{0.43}
\pndef{e12/resnet18c10050/sgd0.0001/adaml2masked-wd0.0002/bnsilentsd}{0.01}
\pndef{e12/resnet18c10050/sgd0.0001/adaml2masked-wd0.0002/fl}{14.6}
\pndef{e12/resnet18c10050/sgd0.0001/adaml2masked-wd0.0002/flsd}{1.4}
\pndef{e12/resnet18c10050/sgd0.0001/adaml2masked-wd0.0002/silent}{1}
\pndef{e12/resnet18c10050/sgd0.0001/adaml2masked-wd0.0002/silentsd}{0}
\pndef{e12/resnet18c10050/sgd0.0001/adaml2masked-wd0.0003/bnactive}{0.53}
\pndef{e12/resnet18c10050/sgd0.0001/adaml2masked-wd0.0003/bnactivesd}{0.00}
\pndef{e12/resnet18c10050/sgd0.0001/adaml2masked-wd0.0003/bnimpsilent}{0.47}
\pndef{e12/resnet18c10050/sgd0.0001/adaml2masked-wd0.0003/bnimpsilentsd}{0.03}
\pndef{e12/resnet18c10050/sgd0.0001/adaml2masked-wd0.0003/bnsilent}{0.47}
\pndef{e12/resnet18c10050/sgd0.0001/adaml2masked-wd0.0003/bnsilentsd}{0.02}
\pndef{e12/resnet18c10050/sgd0.0001/adaml2masked-wd0.0003/fl}{15.1}
\pndef{e12/resnet18c10050/sgd0.0001/adaml2masked-wd0.0003/flsd}{1.3}
\pndef{e12/resnet18c10050/sgd0.0001/adaml2masked-wd0.0003/silent}{2}
\pndef{e12/resnet18c10050/sgd0.0001/adaml2masked-wd0.0003/silentsd}{0}
\pndef{e12/resnet18c10050/sgd0.0001/adaml2masked-wd0.0005/bnactive}{0.47}
\pndef{e12/resnet18c10050/sgd0.0001/adaml2masked-wd0.0005/bnactivesd}{0.00}
\pndef{e12/resnet18c10050/sgd0.0001/adaml2masked-wd0.0005/bnimpsilent}{0.65}
\pndef{e12/resnet18c10050/sgd0.0001/adaml2masked-wd0.0005/bnimpsilentsd}{0.02}
\pndef{e12/resnet18c10050/sgd0.0001/adaml2masked-wd0.0005/bnsilent}{0.63}
\pndef{e12/resnet18c10050/sgd0.0001/adaml2masked-wd0.0005/bnsilentsd}{0.02}
\pndef{e12/resnet18c10050/sgd0.0001/adaml2masked-wd0.0005/fl}{14.6}
\pndef{e12/resnet18c10050/sgd0.0001/adaml2masked-wd0.0005/flsd}{1.5}
\pndef{e12/resnet18c10050/sgd0.0001/adaml2masked-wd0.0005/silent}{2}
\pndef{e12/resnet18c10050/sgd0.0001/adaml2masked-wd0.0005/silentsd}{0}
\pndef{e12/resnet18c10050/sgd0.0001/adaml2masked-wd0.001/bnactive}{0.43}
\pndef{e12/resnet18c10050/sgd0.0001/adaml2masked-wd0.001/bnactivesd}{0.00}
\pndef{e12/resnet18c10050/sgd0.0001/adaml2masked-wd0.001/bnimpsilent}{0.94}
\pndef{e12/resnet18c10050/sgd0.0001/adaml2masked-wd0.001/bnimpsilentsd}{0.01}
\pndef{e12/resnet18c10050/sgd0.0001/adaml2masked-wd0.001/bnsilent}{0.92}
\pndef{e12/resnet18c10050/sgd0.0001/adaml2masked-wd0.001/bnsilentsd}{0.01}
\pndef{e12/resnet18c10050/sgd0.0001/adaml2masked-wd0.001/fl}{12.0}
\pndef{e12/resnet18c10050/sgd0.0001/adaml2masked-wd0.001/flsd}{1.1}
\pndef{e12/resnet18c10050/sgd0.0001/adaml2masked-wd0.001/silent}{3}
\pndef{e12/resnet18c10050/sgd0.0001/adaml2masked-wd0.001/silentsd}{0}
\pndef{e12/resnet18c10050/sgd0.0001/adaml2silentonly-wd0.0001/bnactive}{0.93}
\pndef{e12/resnet18c10050/sgd0.0001/adaml2silentonly-wd0.0001/bnactivesd}{0.00}
\pndef{e12/resnet18c10050/sgd0.0001/adaml2silentonly-wd0.0001/bnimpsilent}{0.26}
\pndef{e12/resnet18c10050/sgd0.0001/adaml2silentonly-wd0.0001/bnimpsilentsd}{0.09}
\pndef{e12/resnet18c10050/sgd0.0001/adaml2silentonly-wd0.0001/bnsilent}{0.25}
\pndef{e12/resnet18c10050/sgd0.0001/adaml2silentonly-wd0.0001/bnsilentsd}{0.03}
\pndef{e12/resnet18c10050/sgd0.0001/adaml2silentonly-wd0.0001/fl}{11.4}
\pndef{e12/resnet18c10050/sgd0.0001/adaml2silentonly-wd0.0001/flsd}{1.0}
\pndef{e12/resnet18c10050/sgd0.0001/adaml2silentonly-wd0.0001/silent}{4}
\pndef{e12/resnet18c10050/sgd0.0001/adaml2silentonly-wd0.0001/silentsd}{0}
\pndef{e12/resnet18c10050/sgd0.0001/adaml2silentonly-wd0.0005/bnactive}{0.63}
\pndef{e12/resnet18c10050/sgd0.0001/adaml2silentonly-wd0.0005/bnactivesd}{0.01}
\pndef{e12/resnet18c10050/sgd0.0001/adaml2silentonly-wd0.0005/bnimpsilent}{0.22}
\pndef{e12/resnet18c10050/sgd0.0001/adaml2silentonly-wd0.0005/bnimpsilentsd}{0.02}
\pndef{e12/resnet18c10050/sgd0.0001/adaml2silentonly-wd0.0005/bnsilent}{0.21}
\pndef{e12/resnet18c10050/sgd0.0001/adaml2silentonly-wd0.0005/bnsilentsd}{0.01}
\pndef{e12/resnet18c10050/sgd0.0001/adaml2silentonly-wd0.0005/fl}{14.3}
\pndef{e12/resnet18c10050/sgd0.0001/adaml2silentonly-wd0.0005/flsd}{0.5}
\pndef{e12/resnet18c10050/sgd0.0001/adaml2silentonly-wd0.0005/silent}{8}
\pndef{e12/resnet18c10050/sgd0.0001/adaml2silentonly-wd0.0005/silentsd}{0}
\pndef{e12/resnet18c10050/sgd0.0001/adaml2silentonly-wd0.001/bnactive}{0.54}
\pndef{e12/resnet18c10050/sgd0.0001/adaml2silentonly-wd0.001/bnactivesd}{0.01}
\pndef{e12/resnet18c10050/sgd0.0001/adaml2silentonly-wd0.001/bnimpsilent}{0.26}
\pndef{e12/resnet18c10050/sgd0.0001/adaml2silentonly-wd0.001/bnimpsilentsd}{0.01}
\pndef{e12/resnet18c10050/sgd0.0001/adaml2silentonly-wd0.001/bnsilent}{0.25}
\pndef{e12/resnet18c10050/sgd0.0001/adaml2silentonly-wd0.001/bnsilentsd}{0.01}
\pndef{e12/resnet18c10050/sgd0.0001/adaml2silentonly-wd0.001/fl}{15.9}
\pndef{e12/resnet18c10050/sgd0.0001/adaml2silentonly-wd0.001/flsd}{0.8}
\pndef{e12/resnet18c10050/sgd0.0001/adaml2silentonly-wd0.001/silent}{11}
\pndef{e12/resnet18c10050/sgd0.0001/adaml2silentonly-wd0.001/silentsd}{1}
\pndef{e12/resnet18c10050/sgd0.0001/adamw-wd0.0001/bnactive}{1.02}
\pndef{e12/resnet18c10050/sgd0.0001/adamw-wd0.0001/bnactivesd}{0.00}
\pndef{e12/resnet18c10050/sgd0.0001/adamw-wd0.0001/bnimpsilent}{--}
\pndef{e12/resnet18c10050/sgd0.0001/adamw-wd0.0001/bnimpsilentsd}{--}
\pndef{e12/resnet18c10050/sgd0.0001/adamw-wd0.0001/bnsilent}{--}
\pndef{e12/resnet18c10050/sgd0.0001/adamw-wd0.0001/bnsilentsd}{--}
\pndef{e12/resnet18c10050/sgd0.0001/adamw-wd0.0001/fl}{11.0}
\pndef{e12/resnet18c10050/sgd0.0001/adamw-wd0.0001/flsd}{1.0}
\pndef{e12/resnet18c10050/sgd0.0001/adamw-wd0.0001/silent}{9}
\pndef{e12/resnet18c10050/sgd0.0001/adamw-wd0.0001/silentsd}{0}
\pndef{e12/resnet18c10050/sgd0.0001/adamw-wd0.0005/bnactive}{1.01}
\pndef{e12/resnet18c10050/sgd0.0001/adamw-wd0.0005/bnactivesd}{0.00}
\pndef{e12/resnet18c10050/sgd0.0001/adamw-wd0.0005/bnimpsilent}{1.04}
\pndef{e12/resnet18c10050/sgd0.0001/adamw-wd0.0005/bnimpsilentsd}{0.00}
\pndef{e12/resnet18c10050/sgd0.0001/adamw-wd0.0005/bnsilent}{1.04}
\pndef{e12/resnet18c10050/sgd0.0001/adamw-wd0.0005/bnsilentsd}{0.00}
\pndef{e12/resnet18c10050/sgd0.0001/adamw-wd0.0005/fl}{11.2}
\pndef{e12/resnet18c10050/sgd0.0001/adamw-wd0.0005/flsd}{0.9}
\pndef{e12/resnet18c10050/sgd0.0001/adamw-wd0.0005/silent}{34}
\pndef{e12/resnet18c10050/sgd0.0001/adamw-wd0.0005/silentsd}{1}
\pndef{e12/resnet18c10050/sgd0.0001/adamw-wd0.001/bnactive}{0.99}
\pndef{e12/resnet18c10050/sgd0.0001/adamw-wd0.001/bnactivesd}{0.00}
\pndef{e12/resnet18c10050/sgd0.0001/adamw-wd0.001/bnimpsilent}{1.04}
\pndef{e12/resnet18c10050/sgd0.0001/adamw-wd0.001/bnimpsilentsd}{0.00}
\pndef{e12/resnet18c10050/sgd0.0001/adamw-wd0.001/bnsilent}{1.03}
\pndef{e12/resnet18c10050/sgd0.0001/adamw-wd0.001/bnsilentsd}{0.00}
\pndef{e12/resnet18c10050/sgd0.0001/adamw-wd0.001/fl}{11.3}
\pndef{e12/resnet18c10050/sgd0.0001/adamw-wd0.001/flsd}{0.4}
\pndef{e12/resnet18c10050/sgd0.0001/adamw-wd0.001/silent}{51}
\pndef{e12/resnet18c10050/sgd0.0001/adamw-wd0.001/silentsd}{1}
\pndef{e12/resnet18c10050/sgd0.0001/adamw-wd0.01/bnactive}{1.05}
\pndef{e12/resnet18c10050/sgd0.0001/adamw-wd0.01/bnactivesd}{--}
\pndef{e12/resnet18c10050/sgd0.0001/adamw-wd0.01/bnimpsilent}{1.00}
\pndef{e12/resnet18c10050/sgd0.0001/adamw-wd0.01/bnimpsilentsd}{0.00}
\pndef{e12/resnet18c10050/sgd0.0001/adamw-wd0.01/bnsilent}{1.00}
\pndef{e12/resnet18c10050/sgd0.0001/adamw-wd0.01/bnsilentsd}{0.00}
\pndef{e12/resnet18c10050/sgd0.0001/adamw-wd0.01/fl}{11.5}
\pndef{e12/resnet18c10050/sgd0.0001/adamw-wd0.01/flsd}{0.9}
\pndef{e12/resnet18c10050/sgd0.0001/adamw-wd0.01/silent}{89}
\pndef{e12/resnet18c10050/sgd0.0001/adamw-wd0.01/silentsd}{0}
\pndef{e12/resnet18c10050/sgd0.0001/adamw-wd0.05/bnactive}{--}
\pndef{e12/resnet18c10050/sgd0.0001/adamw-wd0.05/bnactivesd}{--}
\pndef{e12/resnet18c10050/sgd0.0001/adamw-wd0.05/bnimpsilent}{0.93}
\pndef{e12/resnet18c10050/sgd0.0001/adamw-wd0.05/bnimpsilentsd}{0.00}
\pndef{e12/resnet18c10050/sgd0.0001/adamw-wd0.05/bnsilent}{0.93}
\pndef{e12/resnet18c10050/sgd0.0001/adamw-wd0.05/bnsilentsd}{0.00}
\pndef{e12/resnet18c10050/sgd0.0001/adamw-wd0.05/fl}{11.6}
\pndef{e12/resnet18c10050/sgd0.0001/adamw-wd0.05/flsd}{0.6}
\pndef{e12/resnet18c10050/sgd0.0001/adamw-wd0.05/silent}{97}
\pndef{e12/resnet18c10050/sgd0.0001/adamw-wd0.05/silentsd}{0}
\pndef{e12/resnet18c10050/sgd0.0001/adamw-wd0.1/bnactive}{--}
\pndef{e12/resnet18c10050/sgd0.0001/adamw-wd0.1/bnactivesd}{--}
\pndef{e12/resnet18c10050/sgd0.0001/adamw-wd0.1/bnimpsilent}{0.85}
\pndef{e12/resnet18c10050/sgd0.0001/adamw-wd0.1/bnimpsilentsd}{0.00}
\pndef{e12/resnet18c10050/sgd0.0001/adamw-wd0.1/bnsilent}{0.84}
\pndef{e12/resnet18c10050/sgd0.0001/adamw-wd0.1/bnsilentsd}{0.00}
\pndef{e12/resnet18c10050/sgd0.0001/adamw-wd0.1/fl}{11.9}
\pndef{e12/resnet18c10050/sgd0.0001/adamw-wd0.1/flsd}{0.9}
\pndef{e12/resnet18c10050/sgd0.0001/adamw-wd0.1/silent}{99}
\pndef{e12/resnet18c10050/sgd0.0001/adamw-wd0.1/silentsd}{0}
\pndef{e12/resnet18c10050/sgd0.0001/deep}{layer4}
\pndef{e12/resnet18c10050/sgd0.0001/n}{5}
\pndef{e12d/e12/layeredav/adaml20.0001/adaml2-wd0.001-vs-adamw-wd0.01/ci}{[$+$4.4, $+$4.6]}
\pndef{e12d/e12/layeredav/adaml20.0001/adaml2-wd0.001-vs-adamw-wd0.01/diff}{$+$4.5}
\pndef{e12d/e12/layeredav/adaml20.0001/adaml2-wd0.001-vs-adamw-wd0.01/hw}{0.1}
\pndef{e12d/e12/layeredav/adaml20.0001/adaml2-wd0.001-vs-adamw-wd0.01/n}{5}
\pndef{e12d/e12/layeredav/adaml20.0001/adaml2-wd0.001-vs-adamw-wd0.01/p}{$<$0.001}
\pndef{e12d/e12/layeredav/adaml20.0001/adaml2-wd0.001-vs-adamw-wd0.01/wins}{5/5}
\pndef{e12d/e12/layeredav/adaml20.0001/adaml2-wd0.001-vs-adamw-wd0.05/ci}{[$+$3.7, $+$4.7]}
\pndef{e12d/e12/layeredav/adaml20.0001/adaml2-wd0.001-vs-adamw-wd0.05/diff}{$+$4.2}
\pndef{e12d/e12/layeredav/adaml20.0001/adaml2-wd0.001-vs-adamw-wd0.05/hw}{0.5}
\pndef{e12d/e12/layeredav/adaml20.0001/adaml2-wd0.001-vs-adamw-wd0.05/n}{5}
\pndef{e12d/e12/layeredav/adaml20.0001/adaml2-wd0.001-vs-adamw-wd0.05/p}{$<$0.001}
\pndef{e12d/e12/layeredav/adaml20.0001/adaml2-wd0.001-vs-adamw-wd0.05/wins}{5/5}
\pndef{e12d/e12/layeredav/adaml20.0001/adaml2-wd0.001-vs-adamw-wd0.1/ci}{[$+$3.4, $+$4.9]}
\pndef{e12d/e12/layeredav/adaml20.0001/adaml2-wd0.001-vs-adamw-wd0.1/diff}{$+$4.1}
\pndef{e12d/e12/layeredav/adaml20.0001/adaml2-wd0.001-vs-adamw-wd0.1/hw}{0.8}
\pndef{e12d/e12/layeredav/adaml20.0001/adaml2-wd0.001-vs-adamw-wd0.1/n}{5}
\pndef{e12d/e12/layeredav/adaml20.0001/adaml2-wd0.001-vs-adamw-wd0.1/p}{$<$0.001}
\pndef{e12d/e12/layeredav/adaml20.0001/adaml2-wd0.001-vs-adamw-wd0.1/wins}{5/5}
\pndef{e12d/e12/layeredav/adaml20.0001/wd0.0001/adaml2-vs-adam0/ci}{[$+$0.2, $+$0.7]}
\pndef{e12d/e12/layeredav/adaml20.0001/wd0.0001/adaml2-vs-adam0/diff}{$+$0.5}
\pndef{e12d/e12/layeredav/adaml20.0001/wd0.0001/adaml2-vs-adam0/hw}{0.2}
\pndef{e12d/e12/layeredav/adaml20.0001/wd0.0001/adaml2-vs-adam0/n}{5}
\pndef{e12d/e12/layeredav/adaml20.0001/wd0.0001/adaml2-vs-adam0/p}{0.005}
\pndef{e12d/e12/layeredav/adaml20.0001/wd0.0001/adaml2-vs-adam0/wins}{5/5}
\pndef{e12d/e12/layeredav/adaml20.0001/wd0.0001/adaml2-vs-adaml2masked/ci}{[$-$0.6, $+$0.6]}
\pndef{e12d/e12/layeredav/adaml20.0001/wd0.0001/adaml2-vs-adaml2masked/diff}{0.0}
\pndef{e12d/e12/layeredav/adaml20.0001/wd0.0001/adaml2-vs-adaml2masked/hw}{0.6}
\pndef{e12d/e12/layeredav/adaml20.0001/wd0.0001/adaml2-vs-adaml2masked/n}{5}
\pndef{e12d/e12/layeredav/adaml20.0001/wd0.0001/adaml2-vs-adaml2masked/p}{0.883}
\pndef{e12d/e12/layeredav/adaml20.0001/wd0.0001/adaml2-vs-adaml2masked/wins}{2/5}
\pndef{e12d/e12/layeredav/adaml20.0001/wd0.0001/adaml2-vs-adamw/ci}{[$-$0.1, $+$0.9]}
\pndef{e12d/e12/layeredav/adaml20.0001/wd0.0001/adaml2-vs-adamw/diff}{$+$0.4}
\pndef{e12d/e12/layeredav/adaml20.0001/wd0.0001/adaml2-vs-adamw/hw}{0.5}
\pndef{e12d/e12/layeredav/adaml20.0001/wd0.0001/adaml2-vs-adamw/n}{5}
\pndef{e12d/e12/layeredav/adaml20.0001/wd0.0001/adaml2-vs-adamw/p}{0.073}
\pndef{e12d/e12/layeredav/adaml20.0001/wd0.0001/adaml2-vs-adamw/wins}{5/5}
\pndef{e12d/e12/layeredav/adaml20.0001/wd0.0001/adaml2silentonly-vs-adaml2masked/ci}{[$-$1.1, 0.0]}
\pndef{e12d/e12/layeredav/adaml20.0001/wd0.0001/adaml2silentonly-vs-adaml2masked/diff}{$-$0.6}
\pndef{e12d/e12/layeredav/adaml20.0001/wd0.0001/adaml2silentonly-vs-adaml2masked/hw}{0.6}
\pndef{e12d/e12/layeredav/adaml20.0001/wd0.0001/adaml2silentonly-vs-adaml2masked/n}{5}
\pndef{e12d/e12/layeredav/adaml20.0001/wd0.0001/adaml2silentonly-vs-adaml2masked/p}{0.059}
\pndef{e12d/e12/layeredav/adaml20.0001/wd0.0001/adaml2silentonly-vs-adaml2masked/wins}{1/5}
\pndef{e12d/e12/layeredav/adaml20.0001/wd0.0001/closed}{8}
\pndef{e12d/e12/layeredav/adaml20.0001/wd0.0001/closedref}{0.0001}
\pndef{e12d/e12/layeredav/adaml20.0001/wd0.0001/rule/minred}{-0.5}
\pndef{e12d/e12/layeredav/adaml20.0001/wd0.0001/rule/n}{5}
\pndef{e12d/e12/layeredav/adaml20.0001/wd0.0001/rule/nclear}{0}
\pndef{e12d/e12/layeredav/adaml20.0001/wd0.0005/adaml2-vs-adam0/ci}{[$+$2.0, $+$4.3]}
\pndef{e12d/e12/layeredav/adaml20.0001/wd0.0005/adaml2-vs-adam0/diff}{$+$3.1}
\pndef{e12d/e12/layeredav/adaml20.0001/wd0.0005/adaml2-vs-adam0/hw}{1.2}
\pndef{e12d/e12/layeredav/adaml20.0001/wd0.0005/adaml2-vs-adam0/n}{5}
\pndef{e12d/e12/layeredav/adaml20.0001/wd0.0005/adaml2-vs-adam0/p}{0.002}
\pndef{e12d/e12/layeredav/adaml20.0001/wd0.0005/adaml2-vs-adam0/wins}{5/5}
\pndef{e12d/e12/layeredav/adaml20.0001/wd0.0005/adaml2-vs-adaml2masked/ci}{[$-$0.5, $+$2.2]}
\pndef{e12d/e12/layeredav/adaml20.0001/wd0.0005/adaml2-vs-adaml2masked/diff}{$+$0.9}
\pndef{e12d/e12/layeredav/adaml20.0001/wd0.0005/adaml2-vs-adaml2masked/hw}{1.3}
\pndef{e12d/e12/layeredav/adaml20.0001/wd0.0005/adaml2-vs-adaml2masked/n}{5}
\pndef{e12d/e12/layeredav/adaml20.0001/wd0.0005/adaml2-vs-adaml2masked/p}{0.152}
\pndef{e12d/e12/layeredav/adaml20.0001/wd0.0005/adaml2-vs-adaml2masked/wins}{4/5}
\pndef{e12d/e12/layeredav/adaml20.0001/wd0.0005/adaml2-vs-adamw/ci}{[$+$1.6, $+$4.6]}
\pndef{e12d/e12/layeredav/adaml20.0001/wd0.0005/adaml2-vs-adamw/diff}{$+$3.1}
\pndef{e12d/e12/layeredav/adaml20.0001/wd0.0005/adaml2-vs-adamw/hw}{1.5}
\pndef{e12d/e12/layeredav/adaml20.0001/wd0.0005/adaml2-vs-adamw/n}{5}
\pndef{e12d/e12/layeredav/adaml20.0001/wd0.0005/adaml2-vs-adamw/p}{0.004}
\pndef{e12d/e12/layeredav/adaml20.0001/wd0.0005/adaml2-vs-adamw/wins}{5/5}
\pndef{e12d/e12/layeredav/adaml20.0001/wd0.0005/adaml2silentonly-vs-adaml2masked/ci}{[$-$3.1, $-$0.8]}
\pndef{e12d/e12/layeredav/adaml20.0001/wd0.0005/adaml2silentonly-vs-adaml2masked/diff}{$-$2.0}
\pndef{e12d/e12/layeredav/adaml20.0001/wd0.0005/adaml2silentonly-vs-adaml2masked/hw}{1.2}
\pndef{e12d/e12/layeredav/adaml20.0001/wd0.0005/adaml2silentonly-vs-adaml2masked/n}{5}
\pndef{e12d/e12/layeredav/adaml20.0001/wd0.0005/adaml2silentonly-vs-adaml2masked/p}{0.010}
\pndef{e12d/e12/layeredav/adaml20.0001/wd0.0005/adaml2silentonly-vs-adaml2masked/wins}{0/5}
\pndef{e12d/e12/layeredav/adaml20.0001/wd0.0005/closed}{27}
\pndef{e12d/e12/layeredav/adaml20.0001/wd0.0005/closedref}{0.0005}
\pndef{e12d/e12/layeredav/adaml20.0001/wd0.0005/rule/minred}{-0.6}
\pndef{e12d/e12/layeredav/adaml20.0001/wd0.0005/rule/n}{5}
\pndef{e12d/e12/layeredav/adaml20.0001/wd0.0005/rule/nclear}{1}
\pndef{e12d/e12/layeredav/adaml20.0001/wd0.001/adaml2-vs-adam0/ci}{[$+$4.0, $+$5.0]}
\pndef{e12d/e12/layeredav/adaml20.0001/wd0.001/adaml2-vs-adam0/diff}{$+$4.5}
\pndef{e12d/e12/layeredav/adaml20.0001/wd0.001/adaml2-vs-adam0/hw}{0.5}
\pndef{e12d/e12/layeredav/adaml20.0001/wd0.001/adaml2-vs-adam0/n}{5}
\pndef{e12d/e12/layeredav/adaml20.0001/wd0.001/adaml2-vs-adam0/p}{$<$0.001}
\pndef{e12d/e12/layeredav/adaml20.0001/wd0.001/adaml2-vs-adam0/wins}{5/5}
\pndef{e12d/e12/layeredav/adaml20.0001/wd0.001/adaml2-vs-adaml2masked/ci}{[0.0, $+$1.6]}
\pndef{e12d/e12/layeredav/adaml20.0001/wd0.001/adaml2-vs-adaml2masked/diff}{$+$0.8}
\pndef{e12d/e12/layeredav/adaml20.0001/wd0.001/adaml2-vs-adaml2masked/hw}{0.8}
\pndef{e12d/e12/layeredav/adaml20.0001/wd0.001/adaml2-vs-adaml2masked/n}{5}
\pndef{e12d/e12/layeredav/adaml20.0001/wd0.001/adaml2-vs-adaml2masked/p}{0.057}
\pndef{e12d/e12/layeredav/adaml20.0001/wd0.001/adaml2-vs-adaml2masked/wins}{4/5}
\pndef{e12d/e12/layeredav/adaml20.0001/wd0.001/adaml2-vs-adamw/ci}{[$+$4.0, $+$5.4]}
\pndef{e12d/e12/layeredav/adaml20.0001/wd0.001/adaml2-vs-adamw/diff}{$+$4.7}
\pndef{e12d/e12/layeredav/adaml20.0001/wd0.001/adaml2-vs-adamw/hw}{0.7}
\pndef{e12d/e12/layeredav/adaml20.0001/wd0.001/adaml2-vs-adamw/n}{5}
\pndef{e12d/e12/layeredav/adaml20.0001/wd0.001/adaml2-vs-adamw/p}{$<$0.001}
\pndef{e12d/e12/layeredav/adaml20.0001/wd0.001/adaml2-vs-adamw/wins}{5/5}
\pndef{e12d/e12/layeredav/adaml20.0001/wd0.001/adaml2silentonly-vs-adaml2masked/ci}{[$-$3.0, $-$2.4]}
\pndef{e12d/e12/layeredav/adaml20.0001/wd0.001/adaml2silentonly-vs-adaml2masked/diff}{$-$2.7}
\pndef{e12d/e12/layeredav/adaml20.0001/wd0.001/adaml2silentonly-vs-adaml2masked/hw}{0.3}
\pndef{e12d/e12/layeredav/adaml20.0001/wd0.001/adaml2silentonly-vs-adaml2masked/n}{5}
\pndef{e12d/e12/layeredav/adaml20.0001/wd0.001/adaml2silentonly-vs-adaml2masked/p}{$<$0.001}
\pndef{e12d/e12/layeredav/adaml20.0001/wd0.001/adaml2silentonly-vs-adaml2masked/wins}{0/5}
\pndef{e12d/e12/layeredav/adaml20.0001/wd0.001/closed}{17}
\pndef{e12d/e12/layeredav/adaml20.0001/wd0.001/closedref}{0.001}
\pndef{e12d/e12/layeredav/adaml20.0001/wd0.001/rule/minred}{-0.1}
\pndef{e12d/e12/layeredav/adaml20.0001/wd0.001/rule/n}{5}
\pndef{e12d/e12/layeredav/adaml20.0001/wd0.001/rule/nclear}{0}
\pndef{e12d/e12/layeredav/adaml20.001/adaml2-wd0.001-vs-adamw-wd0.05/ci}{[$+$2.8, $+$4.0]}
\pndef{e12d/e12/layeredav/adaml20.001/adaml2-wd0.001-vs-adamw-wd0.05/diff}{$+$3.4}
\pndef{e12d/e12/layeredav/adaml20.001/adaml2-wd0.001-vs-adamw-wd0.05/hw}{0.6}
\pndef{e12d/e12/layeredav/adaml20.001/adaml2-wd0.001-vs-adamw-wd0.05/n}{5}
\pndef{e12d/e12/layeredav/adaml20.001/adaml2-wd0.001-vs-adamw-wd0.05/p}{$<$0.001}
\pndef{e12d/e12/layeredav/adaml20.001/adaml2-wd0.001-vs-adamw-wd0.05/wins}{5/5}
\pndef{e12d/e12/layeredav/adaml20.001/wd0.001/adaml2-vs-adam0/ci}{[$+$3.1, $+$4.4]}
\pndef{e12d/e12/layeredav/adaml20.001/wd0.001/adaml2-vs-adam0/diff}{$+$3.7}
\pndef{e12d/e12/layeredav/adaml20.001/wd0.001/adaml2-vs-adam0/hw}{0.7}
\pndef{e12d/e12/layeredav/adaml20.001/wd0.001/adaml2-vs-adam0/n}{5}
\pndef{e12d/e12/layeredav/adaml20.001/wd0.001/adaml2-vs-adam0/p}{$<$0.001}
\pndef{e12d/e12/layeredav/adaml20.001/wd0.001/adaml2-vs-adam0/wins}{5/5}
\pndef{e12d/e12/layeredav/adaml20.001/wd0.001/adaml2-vs-adaml2masked/ci}{[0.0, $+$1.2]}
\pndef{e12d/e12/layeredav/adaml20.001/wd0.001/adaml2-vs-adaml2masked/diff}{$+$0.6}
\pndef{e12d/e12/layeredav/adaml20.001/wd0.001/adaml2-vs-adaml2masked/hw}{0.6}
\pndef{e12d/e12/layeredav/adaml20.001/wd0.001/adaml2-vs-adaml2masked/n}{5}
\pndef{e12d/e12/layeredav/adaml20.001/wd0.001/adaml2-vs-adaml2masked/p}{0.055}
\pndef{e12d/e12/layeredav/adaml20.001/wd0.001/adaml2-vs-adaml2masked/wins}{4/5}
\pndef{e12d/e12/layeredav/adaml20.001/wd0.001/adaml2silentonly-vs-adaml2masked/ci}{[$-$3.4, $-$1.8]}
\pndef{e12d/e12/layeredav/adaml20.001/wd0.001/adaml2silentonly-vs-adaml2masked/diff}{$-$2.6}
\pndef{e12d/e12/layeredav/adaml20.001/wd0.001/adaml2silentonly-vs-adaml2masked/hw}{0.8}
\pndef{e12d/e12/layeredav/adaml20.001/wd0.001/adaml2silentonly-vs-adaml2masked/n}{5}
\pndef{e12d/e12/layeredav/adaml20.001/wd0.001/adaml2silentonly-vs-adaml2masked/p}{$<$0.001}
\pndef{e12d/e12/layeredav/adaml20.001/wd0.001/adaml2silentonly-vs-adaml2masked/wins}{0/5}
\pndef{e12d/e12/layeredav/adaml20.001/wd0.001/closed}{17}
\pndef{e12d/e12/layeredav/adaml20.001/wd0.001/closedref}{0.05}
\pndef{e12d/e12/layeredav/adaml20.001/wd0.001/rule/minred}{0.0}
\pndef{e12d/e12/layeredav/adaml20.001/wd0.001/rule/n}{5}
\pndef{e12d/e12/layeredav/adaml20.001/wd0.001/rule/nclear}{0}
\pndef{e12d/e12/resnet18c10050/adaml20.0005/adaml2-wd0.0005-vs-adamw-wd0.05/ci}{[$+$4.6, $+$6.1]}
\pndef{e12d/e12/resnet18c10050/adaml20.0005/adaml2-wd0.0005-vs-adamw-wd0.05/diff}{$+$5.3}
\pndef{e12d/e12/resnet18c10050/adaml20.0005/adaml2-wd0.0005-vs-adamw-wd0.05/hw}{0.7}
\pndef{e12d/e12/resnet18c10050/adaml20.0005/adaml2-wd0.0005-vs-adamw-wd0.05/n}{5}
\pndef{e12d/e12/resnet18c10050/adaml20.0005/adaml2-wd0.0005-vs-adamw-wd0.05/p}{$<$0.001}
\pndef{e12d/e12/resnet18c10050/adaml20.0005/adaml2-wd0.0005-vs-adamw-wd0.05/wins}{5/5}
\pndef{e12d/e12/resnet18c10050/adaml20.0005/wd0.0005/adaml2-vs-adam0/ci}{[$+$4.0, $+$6.2]}
\pndef{e12d/e12/resnet18c10050/adaml20.0005/wd0.0005/adaml2-vs-adam0/diff}{$+$5.1}
\pndef{e12d/e12/resnet18c10050/adaml20.0005/wd0.0005/adaml2-vs-adam0/hw}{1.1}
\pndef{e12d/e12/resnet18c10050/adaml20.0005/wd0.0005/adaml2-vs-adam0/n}{5}
\pndef{e12d/e12/resnet18c10050/adaml20.0005/wd0.0005/adaml2-vs-adam0/p}{$<$0.001}
\pndef{e12d/e12/resnet18c10050/adaml20.0005/wd0.0005/adaml2-vs-adam0/wins}{5/5}
\pndef{e12d/e12/resnet18c10050/adaml20.0005/wd0.0005/adaml2-vs-adaml2masked/ci}{[$-$0.2, $+$1.6]}
\pndef{e12d/e12/resnet18c10050/adaml20.0005/wd0.0005/adaml2-vs-adaml2masked/diff}{$+$0.7}
\pndef{e12d/e12/resnet18c10050/adaml20.0005/wd0.0005/adaml2-vs-adaml2masked/hw}{0.9}
\pndef{e12d/e12/resnet18c10050/adaml20.0005/wd0.0005/adaml2-vs-adaml2masked/n}{5}
\pndef{e12d/e12/resnet18c10050/adaml20.0005/wd0.0005/adaml2-vs-adaml2masked/p}{0.107}
\pndef{e12d/e12/resnet18c10050/adaml20.0005/wd0.0005/adaml2-vs-adaml2masked/wins}{4/5}
\pndef{e12d/e12/resnet18c10050/adaml20.0005/wd0.0005/adaml2silentonly-vs-adaml2masked/ci}{[$-$4.0, $-$1.7]}
\pndef{e12d/e12/resnet18c10050/adaml20.0005/wd0.0005/adaml2silentonly-vs-adaml2masked/diff}{$-$2.8}
\pndef{e12d/e12/resnet18c10050/adaml20.0005/wd0.0005/adaml2silentonly-vs-adaml2masked/hw}{1.2}
\pndef{e12d/e12/resnet18c10050/adaml20.0005/wd0.0005/adaml2silentonly-vs-adaml2masked/n}{5}
\pndef{e12d/e12/resnet18c10050/adaml20.0005/wd0.0005/adaml2silentonly-vs-adaml2masked/p}{0.003}
\pndef{e12d/e12/resnet18c10050/adaml20.0005/wd0.0005/adaml2silentonly-vs-adaml2masked/wins}{0/5}
\pndef{e12d/e12/resnet18c10050/adaml20.0005/wd0.0005/closed}{13}
\pndef{e12d/e12/resnet18c10050/adaml20.0005/wd0.0005/closedref}{0.05}
\pndef{e12d/e12/resnet18c10050/adaml20.0005/wd0.0005/rule/minred}{-0.3}
\pndef{e12d/e12/resnet18c10050/adaml20.0005/wd0.0005/rule/n}{5}
\pndef{e12d/e12/resnet18c10050/adaml20.0005/wd0.0005/rule/nclear}{0}
\pndef{e12d/e12/resnet18c10050/adaml20.001/adaml2-wd0.001-vs-adamw-wd0.05/ci}{[$+$6.1, $+$7.6]}
\pndef{e12d/e12/resnet18c10050/adaml20.001/adaml2-wd0.001-vs-adamw-wd0.05/diff}{$+$6.8}
\pndef{e12d/e12/resnet18c10050/adaml20.001/adaml2-wd0.001-vs-adamw-wd0.05/hw}{0.8}
\pndef{e12d/e12/resnet18c10050/adaml20.001/adaml2-wd0.001-vs-adamw-wd0.05/n}{5}
\pndef{e12d/e12/resnet18c10050/adaml20.001/adaml2-wd0.001-vs-adamw-wd0.05/p}{$<$0.001}
\pndef{e12d/e12/resnet18c10050/adaml20.001/adaml2-wd0.001-vs-adamw-wd0.05/wins}{5/5}
\pndef{e12d/e12/resnet18c10050/adaml20.001/wd0.001/adaml2-vs-adam0/ci}{[$+$5.4, $+$8.3]}
\pndef{e12d/e12/resnet18c10050/adaml20.001/wd0.001/adaml2-vs-adam0/diff}{$+$6.9}
\pndef{e12d/e12/resnet18c10050/adaml20.001/wd0.001/adaml2-vs-adam0/hw}{1.4}
\pndef{e12d/e12/resnet18c10050/adaml20.001/wd0.001/adaml2-vs-adam0/n}{5}
\pndef{e12d/e12/resnet18c10050/adaml20.001/wd0.001/adaml2-vs-adam0/p}{$<$0.001}
\pndef{e12d/e12/resnet18c10050/adaml20.001/wd0.001/adaml2-vs-adam0/wins}{5/5}
\pndef{e12d/e12/resnet18c10050/adaml20.001/wd0.001/adaml2-vs-adaml2masked/ci}{[$+$1.7, $+$5.2]}
\pndef{e12d/e12/resnet18c10050/adaml20.001/wd0.001/adaml2-vs-adaml2masked/diff}{$+$3.5}
\pndef{e12d/e12/resnet18c10050/adaml20.001/wd0.001/adaml2-vs-adaml2masked/hw}{1.7}
\pndef{e12d/e12/resnet18c10050/adaml20.001/wd0.001/adaml2-vs-adaml2masked/n}{5}
\pndef{e12d/e12/resnet18c10050/adaml20.001/wd0.001/adaml2-vs-adaml2masked/p}{0.005}
\pndef{e12d/e12/resnet18c10050/adaml20.001/wd0.001/adaml2-vs-adaml2masked/wins}{5/5}
\pndef{e12d/e12/resnet18c10050/adaml20.001/wd0.001/adaml2silentonly-vs-adaml2masked/ci}{[$-$1.3, $+$1.7]}
\pndef{e12d/e12/resnet18c10050/adaml20.001/wd0.001/adaml2silentonly-vs-adaml2masked/diff}{$+$0.2}
\pndef{e12d/e12/resnet18c10050/adaml20.001/wd0.001/adaml2silentonly-vs-adaml2masked/hw}{1.5}
\pndef{e12d/e12/resnet18c10050/adaml20.001/wd0.001/adaml2silentonly-vs-adaml2masked/n}{5}
\pndef{e12d/e12/resnet18c10050/adaml20.001/wd0.001/adaml2silentonly-vs-adaml2masked/p}{0.742}
\pndef{e12d/e12/resnet18c10050/adaml20.001/wd0.001/adaml2silentonly-vs-adaml2masked/wins}{3/5}
\pndef{e12d/e12/resnet18c10050/adaml20.001/wd0.001/closed}{51}
\pndef{e12d/e12/resnet18c10050/adaml20.001/wd0.001/closedref}{0.05}
\pndef{e12d/e12/resnet18c10050/adaml20.001/wd0.001/rule/minred}{1.9}
\pndef{e12d/e12/resnet18c10050/adaml20.001/wd0.001/rule/n}{5}
\pndef{e12d/e12/resnet18c10050/adaml20.001/wd0.001/rule/nclear}{4}
\pndef{e12d/e12/resnet18c10050/sgd0.0001/adaml2-wd0.001-vs-adamw-wd0.01/ci}{[$+$7.1, $+$8.1]}
\pndef{e12d/e12/resnet18c10050/sgd0.0001/adaml2-wd0.001-vs-adamw-wd0.01/diff}{$+$7.6}
\pndef{e12d/e12/resnet18c10050/sgd0.0001/adaml2-wd0.001-vs-adamw-wd0.01/hw}{0.5}
\pndef{e12d/e12/resnet18c10050/sgd0.0001/adaml2-wd0.001-vs-adamw-wd0.01/n}{5}
\pndef{e12d/e12/resnet18c10050/sgd0.0001/adaml2-wd0.001-vs-adamw-wd0.01/p}{$<$0.001}
\pndef{e12d/e12/resnet18c10050/sgd0.0001/adaml2-wd0.001-vs-adamw-wd0.01/wins}{5/5}
\pndef{e12d/e12/resnet18c10050/sgd0.0001/adaml2-wd0.001-vs-adamw-wd0.05/ci}{[$+$6.8, $+$8.1]}
\pndef{e12d/e12/resnet18c10050/sgd0.0001/adaml2-wd0.001-vs-adamw-wd0.05/diff}{$+$7.5}
\pndef{e12d/e12/resnet18c10050/sgd0.0001/adaml2-wd0.001-vs-adamw-wd0.05/hw}{0.7}
\pndef{e12d/e12/resnet18c10050/sgd0.0001/adaml2-wd0.001-vs-adamw-wd0.05/n}{5}
\pndef{e12d/e12/resnet18c10050/sgd0.0001/adaml2-wd0.001-vs-adamw-wd0.05/p}{$<$0.001}
\pndef{e12d/e12/resnet18c10050/sgd0.0001/adaml2-wd0.001-vs-adamw-wd0.05/wins}{5/5}
\pndef{e12d/e12/resnet18c10050/sgd0.0001/adaml2-wd0.001-vs-adamw-wd0.1/ci}{[$+$6.6, $+$7.8]}
\pndef{e12d/e12/resnet18c10050/sgd0.0001/adaml2-wd0.001-vs-adamw-wd0.1/diff}{$+$7.2}
\pndef{e12d/e12/resnet18c10050/sgd0.0001/adaml2-wd0.001-vs-adamw-wd0.1/hw}{0.6}
\pndef{e12d/e12/resnet18c10050/sgd0.0001/adaml2-wd0.001-vs-adamw-wd0.1/n}{5}
\pndef{e12d/e12/resnet18c10050/sgd0.0001/adaml2-wd0.001-vs-adamw-wd0.1/p}{$<$0.001}
\pndef{e12d/e12/resnet18c10050/sgd0.0001/adaml2-wd0.001-vs-adamw-wd0.1/wins}{5/5}
\pndef{e12d/e12/resnet18c10050/sgd0.0001/wd0.0001/adaml2-vs-adam0/ci}{[$+$1.6, $+$2.6]}
\pndef{e12d/e12/resnet18c10050/sgd0.0001/wd0.0001/adaml2-vs-adam0/diff}{$+$2.1}
\pndef{e12d/e12/resnet18c10050/sgd0.0001/wd0.0001/adaml2-vs-adam0/hw}{0.5}
\pndef{e12d/e12/resnet18c10050/sgd0.0001/wd0.0001/adaml2-vs-adam0/n}{5}
\pndef{e12d/e12/resnet18c10050/sgd0.0001/wd0.0001/adaml2-vs-adam0/p}{$<$0.001}
\pndef{e12d/e12/resnet18c10050/sgd0.0001/wd0.0001/adaml2-vs-adam0/wins}{5/5}
\pndef{e12d/e12/resnet18c10050/sgd0.0001/wd0.0001/adaml2-vs-adaml2masked/ci}{[$-$1.0, $+$0.7]}
\pndef{e12d/e12/resnet18c10050/sgd0.0001/wd0.0001/adaml2-vs-adaml2masked/diff}{$-$0.2}
\pndef{e12d/e12/resnet18c10050/sgd0.0001/wd0.0001/adaml2-vs-adaml2masked/hw}{0.9}
\pndef{e12d/e12/resnet18c10050/sgd0.0001/wd0.0001/adaml2-vs-adaml2masked/n}{5}
\pndef{e12d/e12/resnet18c10050/sgd0.0001/wd0.0001/adaml2-vs-adaml2masked/p}{0.612}
\pndef{e12d/e12/resnet18c10050/sgd0.0001/wd0.0001/adaml2-vs-adaml2masked/wins}{2/5}
\pndef{e12d/e12/resnet18c10050/sgd0.0001/wd0.0001/adaml2-vs-adamw/ci}{[$+$1.3, $+$3.3]}
\pndef{e12d/e12/resnet18c10050/sgd0.0001/wd0.0001/adaml2-vs-adamw/diff}{$+$2.3}
\pndef{e12d/e12/resnet18c10050/sgd0.0001/wd0.0001/adaml2-vs-adamw/hw}{1.0}
\pndef{e12d/e12/resnet18c10050/sgd0.0001/wd0.0001/adaml2-vs-adamw/n}{5}
\pndef{e12d/e12/resnet18c10050/sgd0.0001/wd0.0001/adaml2-vs-adamw/p}{0.003}
\pndef{e12d/e12/resnet18c10050/sgd0.0001/wd0.0001/adaml2-vs-adamw/wins}{5/5}
\pndef{e12d/e12/resnet18c10050/sgd0.0001/wd0.0001/adaml2silentonly-vs-adaml2masked/ci}{[$-$3.1, $-$1.0]}
\pndef{e12d/e12/resnet18c10050/sgd0.0001/wd0.0001/adaml2silentonly-vs-adaml2masked/diff}{$-$2.0}
\pndef{e12d/e12/resnet18c10050/sgd0.0001/wd0.0001/adaml2silentonly-vs-adaml2masked/hw}{1.1}
\pndef{e12d/e12/resnet18c10050/sgd0.0001/wd0.0001/adaml2silentonly-vs-adaml2masked/n}{5}
\pndef{e12d/e12/resnet18c10050/sgd0.0001/wd0.0001/adaml2silentonly-vs-adaml2masked/p}{0.006}
\pndef{e12d/e12/resnet18c10050/sgd0.0001/wd0.0001/adaml2silentonly-vs-adaml2masked/wins}{0/5}
\pndef{e12d/e12/resnet18c10050/sgd0.0001/wd0.0001/closed}{-7}
\pndef{e12d/e12/resnet18c10050/sgd0.0001/wd0.0001/closedref}{0.0001}
\pndef{e12d/e12/resnet18c10050/sgd0.0001/wd0.0001/rule/minred}{-1.0}
\pndef{e12d/e12/resnet18c10050/sgd0.0001/wd0.0001/rule/n}{5}
\pndef{e12d/e12/resnet18c10050/sgd0.0001/wd0.0001/rule/nclear}{0}
\pndef{e12d/e12/resnet18c10050/sgd0.0001/wd0.0002/adaml2-vs-adam0/ci}{[$+$2.4, $+$4.2]}
\pndef{e12d/e12/resnet18c10050/sgd0.0001/wd0.0002/adaml2-vs-adam0/diff}{$+$3.3}
\pndef{e12d/e12/resnet18c10050/sgd0.0001/wd0.0002/adaml2-vs-adam0/hw}{0.9}
\pndef{e12d/e12/resnet18c10050/sgd0.0001/wd0.0002/adaml2-vs-adam0/n}{5}
\pndef{e12d/e12/resnet18c10050/sgd0.0001/wd0.0002/adaml2-vs-adam0/p}{$<$0.001}
\pndef{e12d/e12/resnet18c10050/sgd0.0001/wd0.0002/adaml2-vs-adam0/wins}{5/5}
\pndef{e12d/e12/resnet18c10050/sgd0.0001/wd0.0002/adaml2-vs-adaml2masked/ci}{[$-$1.1, $+$0.8]}
\pndef{e12d/e12/resnet18c10050/sgd0.0001/wd0.0002/adaml2-vs-adaml2masked/diff}{$-$0.1}
\pndef{e12d/e12/resnet18c10050/sgd0.0001/wd0.0002/adaml2-vs-adaml2masked/hw}{0.9}
\pndef{e12d/e12/resnet18c10050/sgd0.0001/wd0.0002/adaml2-vs-adaml2masked/n}{5}
\pndef{e12d/e12/resnet18c10050/sgd0.0001/wd0.0002/adaml2-vs-adaml2masked/p}{0.713}
\pndef{e12d/e12/resnet18c10050/sgd0.0001/wd0.0002/adaml2-vs-adaml2masked/wins}{3/5}
\pndef{e12d/e12/resnet18c10050/sgd0.0001/wd0.0002/closed}{-5}
\pndef{e12d/e12/resnet18c10050/sgd0.0001/wd0.0002/closedref}{0.05}
\pndef{e12d/e12/resnet18c10050/sgd0.0001/wd0.0002/rule/minred}{-1.4}
\pndef{e12d/e12/resnet18c10050/sgd0.0001/wd0.0002/rule/n}{5}
\pndef{e12d/e12/resnet18c10050/sgd0.0001/wd0.0002/rule/nclear}{0}
\pndef{e12d/e12/resnet18c10050/sgd0.0001/wd0.0003/adaml2-vs-adam0/ci}{[$+$4.0, $+$5.7]}
\pndef{e12d/e12/resnet18c10050/sgd0.0001/wd0.0003/adaml2-vs-adam0/diff}{$+$4.9}
\pndef{e12d/e12/resnet18c10050/sgd0.0001/wd0.0003/adaml2-vs-adam0/hw}{0.9}
\pndef{e12d/e12/resnet18c10050/sgd0.0001/wd0.0003/adaml2-vs-adam0/n}{5}
\pndef{e12d/e12/resnet18c10050/sgd0.0001/wd0.0003/adaml2-vs-adam0/p}{$<$0.001}
\pndef{e12d/e12/resnet18c10050/sgd0.0001/wd0.0003/adaml2-vs-adam0/wins}{5/5}
\pndef{e12d/e12/resnet18c10050/sgd0.0001/wd0.0003/adaml2-vs-adaml2masked/ci}{[$-$0.7, $+$2.5]}
\pndef{e12d/e12/resnet18c10050/sgd0.0001/wd0.0003/adaml2-vs-adaml2masked/diff}{$+$0.9}
\pndef{e12d/e12/resnet18c10050/sgd0.0001/wd0.0003/adaml2-vs-adaml2masked/hw}{1.6}
\pndef{e12d/e12/resnet18c10050/sgd0.0001/wd0.0003/adaml2-vs-adaml2masked/n}{5}
\pndef{e12d/e12/resnet18c10050/sgd0.0001/wd0.0003/adaml2-vs-adaml2masked/p}{0.186}
\pndef{e12d/e12/resnet18c10050/sgd0.0001/wd0.0003/adaml2-vs-adaml2masked/wins}{4/5}
\pndef{e12d/e12/resnet18c10050/sgd0.0001/wd0.0003/closed}{21}
\pndef{e12d/e12/resnet18c10050/sgd0.0001/wd0.0003/closedref}{0.05}
\pndef{e12d/e12/resnet18c10050/sgd0.0001/wd0.0003/rule/minred}{-0.3}
\pndef{e12d/e12/resnet18c10050/sgd0.0001/wd0.0003/rule/n}{5}
\pndef{e12d/e12/resnet18c10050/sgd0.0001/wd0.0003/rule/nclear}{1}
\pndef{e12d/e12/resnet18c10050/sgd0.0001/wd0.0005/adaml2-vs-adam0/ci}{[$+$5.0, $+$6.9]}
\pndef{e12d/e12/resnet18c10050/sgd0.0001/wd0.0005/adaml2-vs-adam0/diff}{$+$6.0}
\pndef{e12d/e12/resnet18c10050/sgd0.0001/wd0.0005/adaml2-vs-adam0/hw}{1.0}
\pndef{e12d/e12/resnet18c10050/sgd0.0001/wd0.0005/adaml2-vs-adam0/n}{5}
\pndef{e12d/e12/resnet18c10050/sgd0.0001/wd0.0005/adaml2-vs-adam0/p}{$<$0.001}
\pndef{e12d/e12/resnet18c10050/sgd0.0001/wd0.0005/adaml2-vs-adam0/wins}{5/5}
\pndef{e12d/e12/resnet18c10050/sgd0.0001/wd0.0005/adaml2-vs-adaml2masked/ci}{[$+$1.7, $+$3.2]}
\pndef{e12d/e12/resnet18c10050/sgd0.0001/wd0.0005/adaml2-vs-adaml2masked/diff}{$+$2.5}
\pndef{e12d/e12/resnet18c10050/sgd0.0001/wd0.0005/adaml2-vs-adaml2masked/hw}{0.8}
\pndef{e12d/e12/resnet18c10050/sgd0.0001/wd0.0005/adaml2-vs-adaml2masked/n}{5}
\pndef{e12d/e12/resnet18c10050/sgd0.0001/wd0.0005/adaml2-vs-adaml2masked/p}{$<$0.001}
\pndef{e12d/e12/resnet18c10050/sgd0.0001/wd0.0005/adaml2-vs-adaml2masked/wins}{5/5}
\pndef{e12d/e12/resnet18c10050/sgd0.0001/wd0.0005/adaml2-vs-adamw/ci}{[$+$4.8, $+$6.9]}
\pndef{e12d/e12/resnet18c10050/sgd0.0001/wd0.0005/adaml2-vs-adamw/diff}{$+$5.9}
\pndef{e12d/e12/resnet18c10050/sgd0.0001/wd0.0005/adaml2-vs-adamw/hw}{1.1}
\pndef{e12d/e12/resnet18c10050/sgd0.0001/wd0.0005/adaml2-vs-adamw/n}{5}
\pndef{e12d/e12/resnet18c10050/sgd0.0001/wd0.0005/adaml2-vs-adamw/p}{$<$0.001}
\pndef{e12d/e12/resnet18c10050/sgd0.0001/wd0.0005/adaml2-vs-adamw/wins}{5/5}
\pndef{e12d/e12/resnet18c10050/sgd0.0001/wd0.0005/adaml2silentonly-vs-adaml2masked/ci}{[$-$1.7, $+$1.1]}
\pndef{e12d/e12/resnet18c10050/sgd0.0001/wd0.0005/adaml2silentonly-vs-adaml2masked/diff}{$-$0.3}
\pndef{e12d/e12/resnet18c10050/sgd0.0001/wd0.0005/adaml2silentonly-vs-adaml2masked/hw}{1.4}
\pndef{e12d/e12/resnet18c10050/sgd0.0001/wd0.0005/adaml2silentonly-vs-adaml2masked/n}{5}
\pndef{e12d/e12/resnet18c10050/sgd0.0001/wd0.0005/adaml2silentonly-vs-adaml2masked/p}{0.572}
\pndef{e12d/e12/resnet18c10050/sgd0.0001/wd0.0005/adaml2silentonly-vs-adaml2masked/wins}{2/5}
\pndef{e12d/e12/resnet18c10050/sgd0.0001/wd0.0005/closed}{42}
\pndef{e12d/e12/resnet18c10050/sgd0.0001/wd0.0005/closedref}{0.0005}
\pndef{e12d/e12/resnet18c10050/sgd0.0001/wd0.0005/rule/minred}{1.9}
\pndef{e12d/e12/resnet18c10050/sgd0.0001/wd0.0005/rule/n}{5}
\pndef{e12d/e12/resnet18c10050/sgd0.0001/wd0.0005/rule/nclear}{4}
\pndef{e12d/e12/resnet18c10050/sgd0.0001/wd0.001/adaml2-vs-adam0/ci}{[$+$7.3, $+$8.6]}
\pndef{e12d/e12/resnet18c10050/sgd0.0001/wd0.001/adaml2-vs-adam0/diff}{$+$7.9}
\pndef{e12d/e12/resnet18c10050/sgd0.0001/wd0.001/adaml2-vs-adam0/hw}{0.7}
\pndef{e12d/e12/resnet18c10050/sgd0.0001/wd0.001/adaml2-vs-adam0/n}{5}
\pndef{e12d/e12/resnet18c10050/sgd0.0001/wd0.001/adaml2-vs-adam0/p}{$<$0.001}
\pndef{e12d/e12/resnet18c10050/sgd0.0001/wd0.001/adaml2-vs-adam0/wins}{5/5}
\pndef{e12d/e12/resnet18c10050/sgd0.0001/wd0.001/adaml2-vs-adaml2masked/ci}{[$+$6.6, $+$7.5]}
\pndef{e12d/e12/resnet18c10050/sgd0.0001/wd0.001/adaml2-vs-adaml2masked/diff}{$+$7.1}
\pndef{e12d/e12/resnet18c10050/sgd0.0001/wd0.001/adaml2-vs-adaml2masked/hw}{0.5}
\pndef{e12d/e12/resnet18c10050/sgd0.0001/wd0.001/adaml2-vs-adaml2masked/n}{5}
\pndef{e12d/e12/resnet18c10050/sgd0.0001/wd0.001/adaml2-vs-adaml2masked/p}{$<$0.001}
\pndef{e12d/e12/resnet18c10050/sgd0.0001/wd0.001/adaml2-vs-adaml2masked/wins}{5/5}
\pndef{e12d/e12/resnet18c10050/sgd0.0001/wd0.001/adaml2-vs-adamw/ci}{[$+$6.5, $+$9.0]}
\pndef{e12d/e12/resnet18c10050/sgd0.0001/wd0.001/adaml2-vs-adamw/diff}{$+$7.8}
\pndef{e12d/e12/resnet18c10050/sgd0.0001/wd0.001/adaml2-vs-adamw/hw}{1.3}
\pndef{e12d/e12/resnet18c10050/sgd0.0001/wd0.001/adaml2-vs-adamw/n}{5}
\pndef{e12d/e12/resnet18c10050/sgd0.0001/wd0.001/adaml2-vs-adamw/p}{$<$0.001}
\pndef{e12d/e12/resnet18c10050/sgd0.0001/wd0.001/adaml2-vs-adamw/wins}{5/5}
\pndef{e12d/e12/resnet18c10050/sgd0.0001/wd0.001/adaml2silentonly-vs-adaml2masked/ci}{[$+$3.1, $+$4.7]}
\pndef{e12d/e12/resnet18c10050/sgd0.0001/wd0.001/adaml2silentonly-vs-adaml2masked/diff}{$+$3.9}
\pndef{e12d/e12/resnet18c10050/sgd0.0001/wd0.001/adaml2silentonly-vs-adaml2masked/hw}{0.8}
\pndef{e12d/e12/resnet18c10050/sgd0.0001/wd0.001/adaml2silentonly-vs-adaml2masked/n}{5}
\pndef{e12d/e12/resnet18c10050/sgd0.0001/wd0.001/adaml2silentonly-vs-adaml2masked/p}{$<$0.001}
\pndef{e12d/e12/resnet18c10050/sgd0.0001/wd0.001/adaml2silentonly-vs-adaml2masked/wins}{5/5}
\pndef{e12d/e12/resnet18c10050/sgd0.0001/wd0.001/closed}{91}
\pndef{e12d/e12/resnet18c10050/sgd0.0001/wd0.001/closedref}{0.001}
\pndef{e12d/e12/resnet18c10050/sgd0.0001/wd0.001/rule/minred}{6.8}
\pndef{e12d/e12/resnet18c10050/sgd0.0001/wd0.001/rule/n}{5}
\pndef{e12d/e12/resnet18c10050/sgd0.0001/wd0.001/rule/nclear}{5}
\pndef{e13/cifar10-5t/der/adam0/shared/acc}{92.3}
\pndef{e13/cifar10-5t/der/adam0/shared/accsd}{0.2}
\pndef{e13/cifar10-5t/der/adam0/shared/drop}{1.1}
\pndef{e13/cifar10-5t/der/adam0/shared/dropsd}{0.4}
\pndef{e13/cifar10-5t/der/adam0/shared/jl}{93.1}
\pndef{e13/cifar10-5t/der/adam0/shared/jlsd}{0.1}
\pndef{e13/cifar10-5t/der/adam0/shared/n}{3}
\pndef{e13/cifar10-5t/der/adam0/shared/norm}{1.259}
\pndef{e13/cifar10-5t/der/adam0/shared/normlast}{0.974}
\pndef{e13/cifar10-5t/der/adam0/shared/normlastsd}{0.015}
\pndef{e13/cifar10-5t/der/adam0/shared/normsd}{0.014}
\pndef{e13/cifar10-5t/der/adam0/shared/probe}{91.9}
\pndef{e13/cifar10-5t/der/adam0/shared/probesd}{0.3}
\pndef{e13/cifar10-5t/der/adam0/shared/seeds}{92.5, 92.3, 92.1}
\pndef{e13/cifar10-5t/der/adaml21e-4/shared/acc}{91.8}
\pndef{e13/cifar10-5t/der/adaml21e-4/shared/accsd}{0.4}
\pndef{e13/cifar10-5t/der/adaml21e-4/shared/drop}{1.5}
\pndef{e13/cifar10-5t/der/adaml21e-4/shared/dropsd}{0.3}
\pndef{e13/cifar10-5t/der/adaml21e-4/shared/jl}{93.0}
\pndef{e13/cifar10-5t/der/adaml21e-4/shared/jlsd}{0.2}
\pndef{e13/cifar10-5t/der/adaml21e-4/shared/n}{3}
\pndef{e13/cifar10-5t/der/adaml21e-4/shared/norm}{1.382}
\pndef{e13/cifar10-5t/der/adaml21e-4/shared/normlast}{1.038}
\pndef{e13/cifar10-5t/der/adaml21e-4/shared/normlastsd}{0.038}
\pndef{e13/cifar10-5t/der/adaml21e-4/shared/normsd}{0.087}
\pndef{e13/cifar10-5t/der/adaml21e-4/shared/probe}{92.4}
\pndef{e13/cifar10-5t/der/adaml21e-4/shared/probesd}{0.1}
\pndef{e13/cifar10-5t/der/adaml21e-4/shared/seeds}{92.3, 91.6, 91.5}
\pndef{e13/cifar10-5t/der/adaml25e-4/shared/acc}{88.7}
\pndef{e13/cifar10-5t/der/adaml25e-4/shared/accsd}{0.4}
\pndef{e13/cifar10-5t/der/adaml25e-4/shared/drop}{3.3}
\pndef{e13/cifar10-5t/der/adaml25e-4/shared/dropsd}{0.4}
\pndef{e13/cifar10-5t/der/adaml25e-4/shared/jl}{91.4}
\pndef{e13/cifar10-5t/der/adaml25e-4/shared/jlsd}{0.1}
\pndef{e13/cifar10-5t/der/adaml25e-4/shared/n}{3}
\pndef{e13/cifar10-5t/der/adaml25e-4/shared/norm}{1.578}
\pndef{e13/cifar10-5t/der/adaml25e-4/shared/normlast}{1.088}
\pndef{e13/cifar10-5t/der/adaml25e-4/shared/normlastsd}{0.027}
\pndef{e13/cifar10-5t/der/adaml25e-4/shared/normsd}{0.054}
\pndef{e13/cifar10-5t/der/adaml25e-4/shared/probe}{90.7}
\pndef{e13/cifar10-5t/der/adaml25e-4/shared/probesd}{0.3}
\pndef{e13/cifar10-5t/der/adaml25e-4/shared/seeds}{89.1, 88.7, 88.4}
\pndef{e13/cifar10-5t/der/adamw0.05/shared/acc}{92.3}
\pndef{e13/cifar10-5t/der/adamw0.05/shared/accsd}{0.2}
\pndef{e13/cifar10-5t/der/adamw0.05/shared/drop}{1.0}
\pndef{e13/cifar10-5t/der/adamw0.05/shared/dropsd}{0.3}
\pndef{e13/cifar10-5t/der/adamw0.05/shared/jl}{93.1}
\pndef{e13/cifar10-5t/der/adamw0.05/shared/jlsd}{0.0}
\pndef{e13/cifar10-5t/der/adamw0.05/shared/n}{3}
\pndef{e13/cifar10-5t/der/adamw0.05/shared/norm}{1.266}
\pndef{e13/cifar10-5t/der/adamw0.05/shared/normlast}{0.977}
\pndef{e13/cifar10-5t/der/adamw0.05/shared/normlastsd}{0.014}
\pndef{e13/cifar10-5t/der/adamw0.05/shared/normsd}{0.016}
\pndef{e13/cifar10-5t/der/adamw0.05/shared/probe}{92.0}
\pndef{e13/cifar10-5t/der/adamw0.05/shared/probesd}{0.2}
\pndef{e13/cifar10-5t/der/adamw0.05/shared/seeds}{92.3, 92.5, 92.2}
\pndef{e13/cifar10-5t/der/sgd1e-4/shared/acc}{91.3}
\pndef{e13/cifar10-5t/der/sgd1e-4/shared/accsd}{0.3}
\pndef{e13/cifar10-5t/der/sgd1e-4/shared/drop}{1.1}
\pndef{e13/cifar10-5t/der/sgd1e-4/shared/dropsd}{0.3}
\pndef{e13/cifar10-5t/der/sgd1e-4/shared/jl}{92.2}
\pndef{e13/cifar10-5t/der/sgd1e-4/shared/jlsd}{0.4}
\pndef{e13/cifar10-5t/der/sgd1e-4/shared/n}{3}
\pndef{e13/cifar10-5t/der/sgd1e-4/shared/norm}{1.251}
\pndef{e13/cifar10-5t/der/sgd1e-4/shared/normlast}{0.964}
\pndef{e13/cifar10-5t/der/sgd1e-4/shared/normlastsd}{0.036}
\pndef{e13/cifar10-5t/der/sgd1e-4/shared/normsd}{0.054}
\pndef{e13/cifar10-5t/der/sgd1e-4/shared/probe}{90.3}
\pndef{e13/cifar10-5t/der/sgd1e-4/shared/probesd}{0.4}
\pndef{e13/cifar10-5t/der/sgd1e-4/shared/seeds}{90.9, 91.6, 91.4}
\pndef{e13/cifar10-5t/er/adam0/shared/acc}{93.4}
\pndef{e13/cifar10-5t/er/adam0/shared/accsd}{0.3}
\pndef{e13/cifar10-5t/er/adam0/shared/drop}{2.0}
\pndef{e13/cifar10-5t/er/adam0/shared/dropsd}{0.1}
\pndef{e13/cifar10-5t/er/adam0/shared/jl}{95.1}
\pndef{e13/cifar10-5t/er/adam0/shared/jlsd}{0.3}
\pndef{e13/cifar10-5t/er/adam0/shared/n}{3}
\pndef{e13/cifar10-5t/er/adam0/shared/norm}{1.686}
\pndef{e13/cifar10-5t/er/adam0/shared/normlast}{1.243}
\pndef{e13/cifar10-5t/er/adam0/shared/normlastsd}{0.044}
\pndef{e13/cifar10-5t/er/adam0/shared/normsd}{0.005}
\pndef{e13/cifar10-5t/er/adam0/shared/probe}{93.1}
\pndef{e13/cifar10-5t/er/adam0/shared/probesd}{0.2}
\pndef{e13/cifar10-5t/er/adam0/shared/seeds}{93.4, 93.7, 93.2}
\pndef{e13/cifar10-5t/er/adaml21e-4/shared/acc}{93.1}
\pndef{e13/cifar10-5t/er/adaml21e-4/shared/accsd}{0.7}
\pndef{e13/cifar10-5t/er/adaml21e-4/shared/drop}{2.4}
\pndef{e13/cifar10-5t/er/adaml21e-4/shared/dropsd}{0.6}
\pndef{e13/cifar10-5t/er/adaml21e-4/shared/jl}{95.0}
\pndef{e13/cifar10-5t/er/adaml21e-4/shared/jlsd}{0.3}
\pndef{e13/cifar10-5t/er/adaml21e-4/shared/n}{3}
\pndef{e13/cifar10-5t/er/adaml21e-4/shared/norm}{1.911}
\pndef{e13/cifar10-5t/er/adaml21e-4/shared/normlast}{1.254}
\pndef{e13/cifar10-5t/er/adaml21e-4/shared/normlastsd}{0.069}
\pndef{e13/cifar10-5t/er/adaml21e-4/shared/normsd}{0.090}
\pndef{e13/cifar10-5t/er/adaml21e-4/shared/probe}{93.6}
\pndef{e13/cifar10-5t/er/adaml21e-4/shared/probesd}{0.1}
\pndef{e13/cifar10-5t/er/adaml21e-4/shared/seeds}{93.5, 93.5, 92.3}
\pndef{e13/cifar10-5t/er/adaml25e-4/shared/acc}{91.2}
\pndef{e13/cifar10-5t/er/adaml25e-4/shared/accsd}{0.6}
\pndef{e13/cifar10-5t/er/adaml25e-4/shared/drop}{3.6}
\pndef{e13/cifar10-5t/er/adaml25e-4/shared/dropsd}{0.5}
\pndef{e13/cifar10-5t/er/adaml25e-4/shared/jl}{94.1}
\pndef{e13/cifar10-5t/er/adaml25e-4/shared/jlsd}{0.2}
\pndef{e13/cifar10-5t/er/adaml25e-4/shared/n}{3}
\pndef{e13/cifar10-5t/er/adaml25e-4/shared/norm}{1.888}
\pndef{e13/cifar10-5t/er/adaml25e-4/shared/normlast}{1.163}
\pndef{e13/cifar10-5t/er/adaml25e-4/shared/normlastsd}{0.082}
\pndef{e13/cifar10-5t/er/adaml25e-4/shared/normsd}{0.089}
\pndef{e13/cifar10-5t/er/adaml25e-4/shared/probe}{92.1}
\pndef{e13/cifar10-5t/er/adaml25e-4/shared/probesd}{0.4}
\pndef{e13/cifar10-5t/er/adaml25e-4/shared/seeds}{91.7, 91.3, 90.5}
\pndef{e13/cifar10-5t/er/adamw0.05/shared/acc}{93.5}
\pndef{e13/cifar10-5t/er/adamw0.05/shared/accsd}{0.3}
\pndef{e13/cifar10-5t/er/adamw0.05/shared/drop}{2.0}
\pndef{e13/cifar10-5t/er/adamw0.05/shared/dropsd}{0.1}
\pndef{e13/cifar10-5t/er/adamw0.05/shared/jl}{95.1}
\pndef{e13/cifar10-5t/er/adamw0.05/shared/jlsd}{0.3}
\pndef{e13/cifar10-5t/er/adamw0.05/shared/n}{3}
\pndef{e13/cifar10-5t/er/adamw0.05/shared/norm}{1.692}
\pndef{e13/cifar10-5t/er/adamw0.05/shared/normlast}{1.200}
\pndef{e13/cifar10-5t/er/adamw0.05/shared/normlastsd}{0.028}
\pndef{e13/cifar10-5t/er/adamw0.05/shared/normsd}{0.020}
\pndef{e13/cifar10-5t/er/adamw0.05/shared/probe}{93.1}
\pndef{e13/cifar10-5t/er/adamw0.05/shared/probesd}{0.2}
\pndef{e13/cifar10-5t/er/adamw0.05/shared/seeds}{93.7, 93.7, 93.2}
\pndef{e13/cifar10-5t/er/sgd1e-4/shared/acc}{93.1}
\pndef{e13/cifar10-5t/er/sgd1e-4/shared/accsd}{0.2}
\pndef{e13/cifar10-5t/er/sgd1e-4/shared/drop}{1.6}
\pndef{e13/cifar10-5t/er/sgd1e-4/shared/dropsd}{0.1}
\pndef{e13/cifar10-5t/er/sgd1e-4/shared/jl}{94.4}
\pndef{e13/cifar10-5t/er/sgd1e-4/shared/jlsd}{0.3}
\pndef{e13/cifar10-5t/er/sgd1e-4/shared/n}{3}
\pndef{e13/cifar10-5t/er/sgd1e-4/shared/norm}{1.418}
\pndef{e13/cifar10-5t/er/sgd1e-4/shared/normlast}{1.124}
\pndef{e13/cifar10-5t/er/sgd1e-4/shared/normlastsd}{0.011}
\pndef{e13/cifar10-5t/er/sgd1e-4/shared/normsd}{0.022}
\pndef{e13/cifar10-5t/er/sgd1e-4/shared/probe}{91.9}
\pndef{e13/cifar10-5t/er/sgd1e-4/shared/probesd}{0.2}
\pndef{e13/cifar10-5t/er/sgd1e-4/shared/seeds}{92.9, 93.3, 93.2}
\pndef{e13/cifar10-5t/ewcl100/adam0/shared/acc}{67.3}
\pndef{e13/cifar10-5t/ewcl100/adam0/shared/accsd}{11.8}
\pndef{e13/cifar10-5t/ewcl100/adam0/shared/drop}{34.9}
\pndef{e13/cifar10-5t/ewcl100/adam0/shared/dropsd}{15.2}
\pndef{e13/cifar10-5t/ewcl100/adam0/shared/jl}{95.2}
\pndef{e13/cifar10-5t/ewcl100/adam0/shared/jlsd}{0.3}
\pndef{e13/cifar10-5t/ewcl100/adam0/shared/n}{3}
\pndef{e13/cifar10-5t/ewcl100/adam0/shared/norm}{1.000}
\pndef{e13/cifar10-5t/ewcl100/adam0/shared/normlast}{1.000}
\pndef{e13/cifar10-5t/ewcl100/adam0/shared/normlastsd}{0.000}
\pndef{e13/cifar10-5t/ewcl100/adam0/shared/normsd}{0.000}
\pndef{e13/cifar10-5t/ewcl100/adam0/shared/probe}{92.2}
\pndef{e13/cifar10-5t/ewcl100/adam0/shared/probesd}{0.3}
\pndef{e13/cifar10-5t/ewcl100/adam0/shared/seeds}{62.2, 58.9, 80.7}
\pndef{e13/cifar10-5t/ewcl100/adaml21e-4/shared/acc}{72.8}
\pndef{e13/cifar10-5t/ewcl100/adaml21e-4/shared/accsd}{1.7}
\pndef{e13/cifar10-5t/ewcl100/adaml21e-4/shared/drop}{27.8}
\pndef{e13/cifar10-5t/ewcl100/adaml21e-4/shared/dropsd}{2.1}
\pndef{e13/cifar10-5t/ewcl100/adaml21e-4/shared/jl}{95.1}
\pndef{e13/cifar10-5t/ewcl100/adaml21e-4/shared/jlsd}{0.0}
\pndef{e13/cifar10-5t/ewcl100/adaml21e-4/shared/n}{3}
\pndef{e13/cifar10-5t/ewcl100/adaml21e-4/shared/norm}{0.998}
\pndef{e13/cifar10-5t/ewcl100/adaml21e-4/shared/normlast}{0.994}
\pndef{e13/cifar10-5t/ewcl100/adaml21e-4/shared/normlastsd}{0.002}
\pndef{e13/cifar10-5t/ewcl100/adaml21e-4/shared/normsd}{0.001}
\pndef{e13/cifar10-5t/ewcl100/adaml21e-4/shared/probe}{93.1}
\pndef{e13/cifar10-5t/ewcl100/adaml21e-4/shared/probesd}{0.1}
\pndef{e13/cifar10-5t/ewcl100/adaml21e-4/shared/seeds}{71.1, 74.4, 72.9}
\pndef{e13/cifar10-5t/ewcl100/adaml25e-4/shared/acc}{72.2}
\pndef{e13/cifar10-5t/ewcl100/adaml25e-4/shared/accsd}{0.6}
\pndef{e13/cifar10-5t/ewcl100/adaml25e-4/shared/drop}{27.8}
\pndef{e13/cifar10-5t/ewcl100/adaml25e-4/shared/dropsd}{0.9}
\pndef{e13/cifar10-5t/ewcl100/adaml25e-4/shared/jl}{94.4}
\pndef{e13/cifar10-5t/ewcl100/adaml25e-4/shared/jlsd}{0.1}
\pndef{e13/cifar10-5t/ewcl100/adaml25e-4/shared/n}{3}
\pndef{e13/cifar10-5t/ewcl100/adaml25e-4/shared/norm}{0.977}
\pndef{e13/cifar10-5t/ewcl100/adaml25e-4/shared/normlast}{0.936}
\pndef{e13/cifar10-5t/ewcl100/adaml25e-4/shared/normlastsd}{0.009}
\pndef{e13/cifar10-5t/ewcl100/adaml25e-4/shared/normsd}{0.005}
\pndef{e13/cifar10-5t/ewcl100/adaml25e-4/shared/probe}{92.9}
\pndef{e13/cifar10-5t/ewcl100/adaml25e-4/shared/probesd}{0.2}
\pndef{e13/cifar10-5t/ewcl100/adaml25e-4/shared/seeds}{72.9, 71.7, 72.0}
\pndef{e13/cifar10-5t/ewcl100/adamw0.05/shared/acc}{69.9}
\pndef{e13/cifar10-5t/ewcl100/adamw0.05/shared/accsd}{3.6}
\pndef{e13/cifar10-5t/ewcl100/adamw0.05/shared/drop}{31.4}
\pndef{e13/cifar10-5t/ewcl100/adamw0.05/shared/dropsd}{4.4}
\pndef{e13/cifar10-5t/ewcl100/adamw0.05/shared/jl}{95.1}
\pndef{e13/cifar10-5t/ewcl100/adamw0.05/shared/jlsd}{0.1}
\pndef{e13/cifar10-5t/ewcl100/adamw0.05/shared/n}{3}
\pndef{e13/cifar10-5t/ewcl100/adamw0.05/shared/norm}{1.000}
\pndef{e13/cifar10-5t/ewcl100/adamw0.05/shared/normlast}{1.000}
\pndef{e13/cifar10-5t/ewcl100/adamw0.05/shared/normlastsd}{0.000}
\pndef{e13/cifar10-5t/ewcl100/adamw0.05/shared/normsd}{0.000}
\pndef{e13/cifar10-5t/ewcl100/adamw0.05/shared/probe}{92.1}
\pndef{e13/cifar10-5t/ewcl100/adamw0.05/shared/probesd}{0.3}
\pndef{e13/cifar10-5t/ewcl100/adamw0.05/shared/seeds}{67.1, 68.6, 74.0}
\pndef{e13/cifar10-5t/ewcl100/sgd1e-4/shared/acc}{85.7}
\pndef{e13/cifar10-5t/ewcl100/sgd1e-4/shared/accsd}{1.1}
\pndef{e13/cifar10-5t/ewcl100/sgd1e-4/shared/drop}{9.7}
\pndef{e13/cifar10-5t/ewcl100/sgd1e-4/shared/dropsd}{1.8}
\pndef{e13/cifar10-5t/ewcl100/sgd1e-4/shared/jl}{93.5}
\pndef{e13/cifar10-5t/ewcl100/sgd1e-4/shared/jlsd}{0.4}
\pndef{e13/cifar10-5t/ewcl100/sgd1e-4/shared/n}{3}
\pndef{e13/cifar10-5t/ewcl100/sgd1e-4/shared/norm}{1.000}
\pndef{e13/cifar10-5t/ewcl100/sgd1e-4/shared/normlast}{1.000}
\pndef{e13/cifar10-5t/ewcl100/sgd1e-4/shared/normlastsd}{0.000}
\pndef{e13/cifar10-5t/ewcl100/sgd1e-4/shared/normsd}{0.000}
\pndef{e13/cifar10-5t/ewcl100/sgd1e-4/shared/probe}{89.3}
\pndef{e13/cifar10-5t/ewcl100/sgd1e-4/shared/probesd}{0.2}
\pndef{e13/cifar10-5t/ewcl100/sgd1e-4/shared/seeds}{86.5, 84.5, 86.2}
\pndef{e13/cifar10-5t/lwf/adam0/shared/acc}{95.0}
\pndef{e13/cifar10-5t/lwf/adam0/shared/accsd}{0.0}
\pndef{e13/cifar10-5t/lwf/adam0/shared/drop}{0.6}
\pndef{e13/cifar10-5t/lwf/adam0/shared/dropsd}{0.2}
\pndef{e13/cifar10-5t/lwf/adam0/shared/jl}{95.5}
\pndef{e13/cifar10-5t/lwf/adam0/shared/jlsd}{0.1}
\pndef{e13/cifar10-5t/lwf/adam0/shared/n}{3}
\pndef{e13/cifar10-5t/lwf/adam0/shared/norm}{1.150}
\pndef{e13/cifar10-5t/lwf/adam0/shared/normlast}{0.969}
\pndef{e13/cifar10-5t/lwf/adam0/shared/normlastsd}{0.003}
\pndef{e13/cifar10-5t/lwf/adam0/shared/normsd}{0.004}
\pndef{e13/cifar10-5t/lwf/adam0/shared/probe}{94.4}
\pndef{e13/cifar10-5t/lwf/adam0/shared/probesd}{0.2}
\pndef{e13/cifar10-5t/lwf/adam0/shared/seeds}{95.0, 95.0, 95.0}
\pndef{e13/cifar10-5t/lwf/adaml21e-4/shared/acc}{94.9}
\pndef{e13/cifar10-5t/lwf/adaml21e-4/shared/accsd}{0.2}
\pndef{e13/cifar10-5t/lwf/adaml21e-4/shared/drop}{0.8}
\pndef{e13/cifar10-5t/lwf/adaml21e-4/shared/dropsd}{0.0}
\pndef{e13/cifar10-5t/lwf/adaml21e-4/shared/jl}{95.6}
\pndef{e13/cifar10-5t/lwf/adaml21e-4/shared/jlsd}{0.2}
\pndef{e13/cifar10-5t/lwf/adaml21e-4/shared/n}{3}
\pndef{e13/cifar10-5t/lwf/adaml21e-4/shared/norm}{1.469}
\pndef{e13/cifar10-5t/lwf/adaml21e-4/shared/normlast}{1.040}
\pndef{e13/cifar10-5t/lwf/adaml21e-4/shared/normlastsd}{0.019}
\pndef{e13/cifar10-5t/lwf/adaml21e-4/shared/normsd}{0.019}
\pndef{e13/cifar10-5t/lwf/adaml21e-4/shared/probe}{94.9}
\pndef{e13/cifar10-5t/lwf/adaml21e-4/shared/probesd}{0.0}
\pndef{e13/cifar10-5t/lwf/adaml21e-4/shared/seeds}{94.8, 95.2, 94.8}
\pndef{e13/cifar10-5t/lwf/adaml25e-4/shared/acc}{94.2}
\pndef{e13/cifar10-5t/lwf/adaml25e-4/shared/accsd}{0.3}
\pndef{e13/cifar10-5t/lwf/adaml25e-4/shared/drop}{1.7}
\pndef{e13/cifar10-5t/lwf/adaml25e-4/shared/dropsd}{0.3}
\pndef{e13/cifar10-5t/lwf/adaml25e-4/shared/jl}{95.6}
\pndef{e13/cifar10-5t/lwf/adaml25e-4/shared/jlsd}{0.1}
\pndef{e13/cifar10-5t/lwf/adaml25e-4/shared/n}{3}
\pndef{e13/cifar10-5t/lwf/adaml25e-4/shared/norm}{1.816}
\pndef{e13/cifar10-5t/lwf/adaml25e-4/shared/normlast}{1.109}
\pndef{e13/cifar10-5t/lwf/adaml25e-4/shared/normlastsd}{0.003}
\pndef{e13/cifar10-5t/lwf/adaml25e-4/shared/normsd}{0.073}
\pndef{e13/cifar10-5t/lwf/adaml25e-4/shared/probe}{94.7}
\pndef{e13/cifar10-5t/lwf/adaml25e-4/shared/probesd}{0.1}
\pndef{e13/cifar10-5t/lwf/adaml25e-4/shared/seeds}{94.2, 94.5, 93.9}
\pndef{e13/cifar10-5t/lwf/adamw0.05/shared/acc}{95.1}
\pndef{e13/cifar10-5t/lwf/adamw0.05/shared/accsd}{0.1}
\pndef{e13/cifar10-5t/lwf/adamw0.05/shared/drop}{0.4}
\pndef{e13/cifar10-5t/lwf/adamw0.05/shared/dropsd}{0.2}
\pndef{e13/cifar10-5t/lwf/adamw0.05/shared/jl}{95.4}
\pndef{e13/cifar10-5t/lwf/adamw0.05/shared/jlsd}{0.1}
\pndef{e13/cifar10-5t/lwf/adamw0.05/shared/n}{3}
\pndef{e13/cifar10-5t/lwf/adamw0.05/shared/norm}{1.162}
\pndef{e13/cifar10-5t/lwf/adamw0.05/shared/normlast}{0.954}
\pndef{e13/cifar10-5t/lwf/adamw0.05/shared/normlastsd}{0.013}
\pndef{e13/cifar10-5t/lwf/adamw0.05/shared/normsd}{0.007}
\pndef{e13/cifar10-5t/lwf/adamw0.05/shared/probe}{94.5}
\pndef{e13/cifar10-5t/lwf/adamw0.05/shared/probesd}{0.1}
\pndef{e13/cifar10-5t/lwf/adamw0.05/shared/seeds}{95.0, 95.2, 95.1}
\pndef{e13/cifar10-5t/lwf/sgd1e-4/shared/acc}{94.3}
\pndef{e13/cifar10-5t/lwf/sgd1e-4/shared/accsd}{0.3}
\pndef{e13/cifar10-5t/lwf/sgd1e-4/shared/drop}{0.5}
\pndef{e13/cifar10-5t/lwf/sgd1e-4/shared/dropsd}{0.2}
\pndef{e13/cifar10-5t/lwf/sgd1e-4/shared/jl}{94.7}
\pndef{e13/cifar10-5t/lwf/sgd1e-4/shared/jlsd}{0.2}
\pndef{e13/cifar10-5t/lwf/sgd1e-4/shared/n}{3}
\pndef{e13/cifar10-5t/lwf/sgd1e-4/shared/norm}{1.017}
\pndef{e13/cifar10-5t/lwf/sgd1e-4/shared/normlast}{0.946}
\pndef{e13/cifar10-5t/lwf/sgd1e-4/shared/normlastsd}{0.009}
\pndef{e13/cifar10-5t/lwf/sgd1e-4/shared/normsd}{0.005}
\pndef{e13/cifar10-5t/lwf/sgd1e-4/shared/probe}{93.0}
\pndef{e13/cifar10-5t/lwf/sgd1e-4/shared/probesd}{0.4}
\pndef{e13/cifar10-5t/lwf/sgd1e-4/shared/seeds}{94.0, 94.6, 94.3}
\pndef{e13/cifar10-5t/uniform/adam0/shared/acc}{63.7}
\pndef{e13/cifar10-5t/uniform/adam0/shared/accsd}{12.8}
\pndef{e13/cifar10-5t/uniform/adam0/shared/drop}{40.4}
\pndef{e13/cifar10-5t/uniform/adam0/shared/dropsd}{16.0}
\pndef{e13/cifar10-5t/uniform/adam0/shared/jl}{96.0}
\pndef{e13/cifar10-5t/uniform/adam0/shared/jlsd}{0.0}
\pndef{e13/cifar10-5t/uniform/adam0/shared/n}{3}
\pndef{e13/cifar10-5t/uniform/adam0/shared/norm}{1.000}
\pndef{e13/cifar10-5t/uniform/adam0/shared/normlast}{1.000}
\pndef{e13/cifar10-5t/uniform/adam0/shared/normlastsd}{0.000}
\pndef{e13/cifar10-5t/uniform/adam0/shared/normsd}{0.000}
\pndef{e13/cifar10-5t/uniform/adam0/shared/probe}{86.8}
\pndef{e13/cifar10-5t/uniform/adam0/shared/probesd}{0.4}
\pndef{e13/cifar10-5t/uniform/adam0/shared/seeds}{70.4, 49.0, 71.6}
\pndef{e13/cifar10-5t/uniform/adaml21e-4/shared/acc}{61.4}
\pndef{e13/cifar10-5t/uniform/adaml21e-4/shared/accsd}{4.8}
\pndef{e13/cifar10-5t/uniform/adaml21e-4/shared/drop}{43.1}
\pndef{e13/cifar10-5t/uniform/adaml21e-4/shared/dropsd}{6.2}
\pndef{e13/cifar10-5t/uniform/adaml21e-4/shared/jl}{95.8}
\pndef{e13/cifar10-5t/uniform/adaml21e-4/shared/jlsd}{0.2}
\pndef{e13/cifar10-5t/uniform/adaml21e-4/shared/n}{3}
\pndef{e13/cifar10-5t/uniform/adaml21e-4/shared/norm}{0.000}
\pndef{e13/cifar10-5t/uniform/adaml21e-4/shared/normlast}{0.000}
\pndef{e13/cifar10-5t/uniform/adaml21e-4/shared/normlastsd}{0.000}
\pndef{e13/cifar10-5t/uniform/adaml21e-4/shared/normsd}{0.000}
\pndef{e13/cifar10-5t/uniform/adaml21e-4/shared/probe}{82.9}
\pndef{e13/cifar10-5t/uniform/adaml21e-4/shared/probesd}{0.6}
\pndef{e13/cifar10-5t/uniform/adaml21e-4/shared/seeds}{63.1, 56.0, 65.1}
\pndef{e13/cifar10-5t/uniform/adaml25e-4/shared/acc}{58.2}
\pndef{e13/cifar10-5t/uniform/adaml25e-4/shared/accsd}{4.2}
\pndef{e13/cifar10-5t/uniform/adaml25e-4/shared/drop}{46.7}
\pndef{e13/cifar10-5t/uniform/adaml25e-4/shared/dropsd}{5.1}
\pndef{e13/cifar10-5t/uniform/adaml25e-4/shared/jl}{95.6}
\pndef{e13/cifar10-5t/uniform/adaml25e-4/shared/jlsd}{0.2}
\pndef{e13/cifar10-5t/uniform/adaml25e-4/shared/n}{3}
\pndef{e13/cifar10-5t/uniform/adaml25e-4/shared/norm}{0.000}
\pndef{e13/cifar10-5t/uniform/adaml25e-4/shared/normlast}{0.000}
\pndef{e13/cifar10-5t/uniform/adaml25e-4/shared/normlastsd}{0.000}
\pndef{e13/cifar10-5t/uniform/adaml25e-4/shared/normsd}{0.000}
\pndef{e13/cifar10-5t/uniform/adaml25e-4/shared/probe}{78.8}
\pndef{e13/cifar10-5t/uniform/adaml25e-4/shared/probesd}{0.6}
\pndef{e13/cifar10-5t/uniform/adaml25e-4/shared/seeds}{57.1, 54.7, 62.9}
\pndef{e13/cifar10-5t/uniform/adamw0.05/shared/acc}{64.9}
\pndef{e13/cifar10-5t/uniform/adamw0.05/shared/accsd}{10.8}
\pndef{e13/cifar10-5t/uniform/adamw0.05/shared/drop}{38.7}
\pndef{e13/cifar10-5t/uniform/adamw0.05/shared/dropsd}{13.5}
\pndef{e13/cifar10-5t/uniform/adamw0.05/shared/jl}{95.9}
\pndef{e13/cifar10-5t/uniform/adamw0.05/shared/jlsd}{0.0}
\pndef{e13/cifar10-5t/uniform/adamw0.05/shared/n}{3}
\pndef{e13/cifar10-5t/uniform/adamw0.05/shared/norm}{0.953}
\pndef{e13/cifar10-5t/uniform/adamw0.05/shared/normlast}{0.981}
\pndef{e13/cifar10-5t/uniform/adamw0.05/shared/normlastsd}{0.000}
\pndef{e13/cifar10-5t/uniform/adamw0.05/shared/normsd}{0.000}
\pndef{e13/cifar10-5t/uniform/adamw0.05/shared/probe}{86.2}
\pndef{e13/cifar10-5t/uniform/adamw0.05/shared/probesd}{0.5}
\pndef{e13/cifar10-5t/uniform/adamw0.05/shared/seeds}{69.9, 52.5, 72.4}
\pndef{e13/cifar10-5t/uniform/sgd1e-4/shared/acc}{72.0}
\pndef{e13/cifar10-5t/uniform/sgd1e-4/shared/accsd}{2.2}
\pndef{e13/cifar10-5t/uniform/sgd1e-4/shared/drop}{29.0}
\pndef{e13/cifar10-5t/uniform/sgd1e-4/shared/dropsd}{2.6}
\pndef{e13/cifar10-5t/uniform/sgd1e-4/shared/jl}{95.2}
\pndef{e13/cifar10-5t/uniform/sgd1e-4/shared/jlsd}{0.2}
\pndef{e13/cifar10-5t/uniform/sgd1e-4/shared/n}{3}
\pndef{e13/cifar10-5t/uniform/sgd1e-4/shared/norm}{0.954}
\pndef{e13/cifar10-5t/uniform/sgd1e-4/shared/normlast}{0.981}
\pndef{e13/cifar10-5t/uniform/sgd1e-4/shared/normlastsd}{0.000}
\pndef{e13/cifar10-5t/uniform/sgd1e-4/shared/normsd}{0.000}
\pndef{e13/cifar10-5t/uniform/sgd1e-4/shared/probe}{85.6}
\pndef{e13/cifar10-5t/uniform/sgd1e-4/shared/probesd}{0.2}
\pndef{e13/cifar10-5t/uniform/sgd1e-4/shared/seeds}{69.5, 73.1, 73.6}
\pndef{e13/cifar100-10t-cil/der/adam0/shared/acc}{7.7}
\pndef{e13/cifar100-10t-cil/der/adam0/shared/accsd}{0.0}
\pndef{e13/cifar100-10t-cil/der/adam0/shared/cilnormratio}{1.631}
\pndef{e13/cifar100-10t-cil/der/adam0/shared/cilnormratiosd}{0.008}
\pndef{e13/cifar100-10t-cil/der/adam0/shared/cilrec}{100.0}
\pndef{e13/cifar100-10t-cil/der/adam0/shared/cilrecsd}{0.0}
\pndef{e13/cifar100-10t-cil/der/adam0/shared/cilrecwa}{0.0}
\pndef{e13/cifar100-10t-cil/der/adam0/shared/cilrecwasd}{0.0}
\pndef{e13/cifar100-10t-cil/der/adam0/shared/cilunit}{13.3}
\pndef{e13/cifar100-10t-cil/der/adam0/shared/cilunitsd}{0.8}
\pndef{e13/cifar100-10t-cil/der/adam0/shared/cilwa}{5.8}
\pndef{e13/cifar100-10t-cil/der/adam0/shared/cilwasd}{0.6}
\pndef{e13/cifar100-10t-cil/der/adam0/shared/drop}{71.1}
\pndef{e13/cifar100-10t-cil/der/adam0/shared/dropsd}{0.7}
\pndef{e13/cifar100-10t-cil/der/adam0/shared/jl}{71.7}
\pndef{e13/cifar100-10t-cil/der/adam0/shared/jlsd}{0.6}
\pndef{e13/cifar100-10t-cil/der/adam0/shared/n}{3}
\pndef{e13/cifar100-10t-cil/der/adam0/shared/norm}{0.955}
\pndef{e13/cifar100-10t-cil/der/adam0/shared/normlast}{0.931}
\pndef{e13/cifar100-10t-cil/der/adam0/shared/normlastsd}{0.006}
\pndef{e13/cifar100-10t-cil/der/adam0/shared/normsd}{0.005}
\pndef{e13/cifar100-10t-cil/der/adam0/shared/probe}{73.7}
\pndef{e13/cifar100-10t-cil/der/adam0/shared/probesd}{1.2}
\pndef{e13/cifar100-10t-cil/der/adam0/shared/seeds}{7.7, 7.8, 7.7}
\pndef{e13/cifar100-10t-cil/der/adam0/shared/tilacc}{62.2}
\pndef{e13/cifar100-10t-cil/der/adam0/shared/tilaccsd}{0.3}
\pndef{e13/cifar100-10t-cil/der/adam0/shared_reinit/acc}{7.7}
\pndef{e13/cifar100-10t-cil/der/adam0/shared_reinit/accsd}{0.2}
\pndef{e13/cifar100-10t-cil/der/adam0/shared_reinit/cilnormratio}{1.626}
\pndef{e13/cifar100-10t-cil/der/adam0/shared_reinit/cilnormratiosd}{0.024}
\pndef{e13/cifar100-10t-cil/der/adam0/shared_reinit/cilrec}{100.0}
\pndef{e13/cifar100-10t-cil/der/adam0/shared_reinit/cilrecsd}{0.0}
\pndef{e13/cifar100-10t-cil/der/adam0/shared_reinit/cilrecwa}{0.0}
\pndef{e13/cifar100-10t-cil/der/adam0/shared_reinit/cilrecwasd}{0.0}
\pndef{e13/cifar100-10t-cil/der/adam0/shared_reinit/cilunit}{13.5}
\pndef{e13/cifar100-10t-cil/der/adam0/shared_reinit/cilunitsd}{1.0}
\pndef{e13/cifar100-10t-cil/der/adam0/shared_reinit/cilwa}{5.8}
\pndef{e13/cifar100-10t-cil/der/adam0/shared_reinit/cilwasd}{0.3}
\pndef{e13/cifar100-10t-cil/der/adam0/shared_reinit/drop}{70.8}
\pndef{e13/cifar100-10t-cil/der/adam0/shared_reinit/dropsd}{0.4}
\pndef{e13/cifar100-10t-cil/der/adam0/shared_reinit/jl}{71.4}
\pndef{e13/cifar100-10t-cil/der/adam0/shared_reinit/jlsd}{0.5}
\pndef{e13/cifar100-10t-cil/der/adam0/shared_reinit/n}{3}
\pndef{e13/cifar100-10t-cil/der/adam0/shared_reinit/norm}{0.957}
\pndef{e13/cifar100-10t-cil/der/adam0/shared_reinit/normlast}{0.932}
\pndef{e13/cifar100-10t-cil/der/adam0/shared_reinit/normlastsd}{0.004}
\pndef{e13/cifar100-10t-cil/der/adam0/shared_reinit/normsd}{0.004}
\pndef{e13/cifar100-10t-cil/der/adam0/shared_reinit/probe}{73.8}
\pndef{e13/cifar100-10t-cil/der/adam0/shared_reinit/probesd}{0.4}
\pndef{e13/cifar100-10t-cil/der/adam0/shared_reinit/seeds}{7.5, 7.8, 7.6}
\pndef{e13/cifar100-10t-cil/der/adam0/shared_reinit/tilacc}{62.3}
\pndef{e13/cifar100-10t-cil/der/adam0/shared_reinit/tilaccsd}{0.4}
\pndef{e13/cifar100-10t-cil/der/adaml21e-4/shared/acc}{6.1}
\pndef{e13/cifar100-10t-cil/der/adaml21e-4/shared/accsd}{0.1}
\pndef{e13/cifar100-10t-cil/der/adaml21e-4/shared/cilnormratio}{1.636}
\pndef{e13/cifar100-10t-cil/der/adaml21e-4/shared/cilnormratiosd}{0.034}
\pndef{e13/cifar100-10t-cil/der/adaml21e-4/shared/cilrec}{100.0}
\pndef{e13/cifar100-10t-cil/der/adaml21e-4/shared/cilrecsd}{0.0}
\pndef{e13/cifar100-10t-cil/der/adaml21e-4/shared/cilrecwa}{0.0}
\pndef{e13/cifar100-10t-cil/der/adaml21e-4/shared/cilrecwasd}{0.0}
\pndef{e13/cifar100-10t-cil/der/adaml21e-4/shared/cilunit}{9.1}
\pndef{e13/cifar100-10t-cil/der/adaml21e-4/shared/cilunitsd}{0.1}
\pndef{e13/cifar100-10t-cil/der/adaml21e-4/shared/cilwa}{4.4}
\pndef{e13/cifar100-10t-cil/der/adaml21e-4/shared/cilwasd}{0.4}
\pndef{e13/cifar100-10t-cil/der/adaml21e-4/shared/drop}{63.1}
\pndef{e13/cifar100-10t-cil/der/adaml21e-4/shared/dropsd}{0.9}
\pndef{e13/cifar100-10t-cil/der/adaml21e-4/shared/jl}{62.9}
\pndef{e13/cifar100-10t-cil/der/adaml21e-4/shared/jlsd}{0.9}
\pndef{e13/cifar100-10t-cil/der/adaml21e-4/shared/n}{3}
\pndef{e13/cifar100-10t-cil/der/adaml21e-4/shared/norm}{1.000}
\pndef{e13/cifar100-10t-cil/der/adaml21e-4/shared/normlast}{0.920}
\pndef{e13/cifar100-10t-cil/der/adaml21e-4/shared/normlastsd}{0.011}
\pndef{e13/cifar100-10t-cil/der/adaml21e-4/shared/normsd}{0.012}
\pndef{e13/cifar100-10t-cil/der/adaml21e-4/shared/probe}{70.8}
\pndef{e13/cifar100-10t-cil/der/adaml21e-4/shared/probesd}{1.1}
\pndef{e13/cifar100-10t-cil/der/adaml21e-4/shared/seeds}{6.0, 6.1, 6.2}
\pndef{e13/cifar100-10t-cil/der/adaml21e-4/shared/tilacc}{52.8}
\pndef{e13/cifar100-10t-cil/der/adaml21e-4/shared/tilaccsd}{1.1}
\pndef{e13/cifar100-10t-cil/der/adaml21e-4/shared_reinit/acc}{7.8}
\pndef{e13/cifar100-10t-cil/der/adaml21e-4/shared_reinit/accsd}{0.1}
\pndef{e13/cifar100-10t-cil/der/adaml21e-4/shared_reinit/cilnormratio}{1.563}
\pndef{e13/cifar100-10t-cil/der/adaml21e-4/shared_reinit/cilnormratiosd}{0.016}
\pndef{e13/cifar100-10t-cil/der/adaml21e-4/shared_reinit/cilrec}{100.0}
\pndef{e13/cifar100-10t-cil/der/adaml21e-4/shared_reinit/cilrecsd}{0.0}
\pndef{e13/cifar100-10t-cil/der/adaml21e-4/shared_reinit/cilrecwa}{0.0}
\pndef{e13/cifar100-10t-cil/der/adaml21e-4/shared_reinit/cilrecwasd}{0.0}
\pndef{e13/cifar100-10t-cil/der/adaml21e-4/shared_reinit/cilunit}{10.5}
\pndef{e13/cifar100-10t-cil/der/adaml21e-4/shared_reinit/cilunitsd}{1.3}
\pndef{e13/cifar100-10t-cil/der/adaml21e-4/shared_reinit/cilwa}{5.6}
\pndef{e13/cifar100-10t-cil/der/adaml21e-4/shared_reinit/cilwasd}{0.1}
\pndef{e13/cifar100-10t-cil/der/adaml21e-4/shared_reinit/drop}{71.6}
\pndef{e13/cifar100-10t-cil/der/adaml21e-4/shared_reinit/dropsd}{0.2}
\pndef{e13/cifar100-10t-cil/der/adaml21e-4/shared_reinit/jl}{72.2}
\pndef{e13/cifar100-10t-cil/der/adaml21e-4/shared_reinit/jlsd}{0.2}
\pndef{e13/cifar100-10t-cil/der/adaml21e-4/shared_reinit/n}{3}
\pndef{e13/cifar100-10t-cil/der/adaml21e-4/shared_reinit/norm}{1.029}
\pndef{e13/cifar100-10t-cil/der/adaml21e-4/shared_reinit/normlast}{0.927}
\pndef{e13/cifar100-10t-cil/der/adaml21e-4/shared_reinit/normlastsd}{0.005}
\pndef{e13/cifar100-10t-cil/der/adaml21e-4/shared_reinit/normsd}{0.014}
\pndef{e13/cifar100-10t-cil/der/adaml21e-4/shared_reinit/probe}{72.9}
\pndef{e13/cifar100-10t-cil/der/adaml21e-4/shared_reinit/probesd}{0.1}
\pndef{e13/cifar100-10t-cil/der/adaml21e-4/shared_reinit/seeds}{7.8, 7.9, 7.7}
\pndef{e13/cifar100-10t-cil/der/adaml21e-4/shared_reinit/tilacc}{59.5}
\pndef{e13/cifar100-10t-cil/der/adaml21e-4/shared_reinit/tilaccsd}{0.8}
\pndef{e13/cifar100-10t-cil/der/adaml25e-4/shared/acc}{5.4}
\pndef{e13/cifar100-10t-cil/der/adaml25e-4/shared/accsd}{0.6}
\pndef{e13/cifar100-10t-cil/der/adaml25e-4/shared/cilnormratio}{1.588}
\pndef{e13/cifar100-10t-cil/der/adaml25e-4/shared/cilnormratiosd}{0.042}
\pndef{e13/cifar100-10t-cil/der/adaml25e-4/shared/cilrec}{100.0}
\pndef{e13/cifar100-10t-cil/der/adaml25e-4/shared/cilrecsd}{0.0}
\pndef{e13/cifar100-10t-cil/der/adaml25e-4/shared/cilrecwa}{0.0}
\pndef{e13/cifar100-10t-cil/der/adaml25e-4/shared/cilrecwasd}{0.0}
\pndef{e13/cifar100-10t-cil/der/adaml25e-4/shared/cilunit}{6.9}
\pndef{e13/cifar100-10t-cil/der/adaml25e-4/shared/cilunitsd}{0.4}
\pndef{e13/cifar100-10t-cil/der/adaml25e-4/shared/cilwa}{3.6}
\pndef{e13/cifar100-10t-cil/der/adaml25e-4/shared/cilwasd}{0.5}
\pndef{e13/cifar100-10t-cil/der/adaml25e-4/shared/drop}{59.9}
\pndef{e13/cifar100-10t-cil/der/adaml25e-4/shared/dropsd}{1.6}
\pndef{e13/cifar100-10t-cil/der/adaml25e-4/shared/jl}{59.3}
\pndef{e13/cifar100-10t-cil/der/adaml25e-4/shared/jlsd}{1.9}
\pndef{e13/cifar100-10t-cil/der/adaml25e-4/shared/n}{3}
\pndef{e13/cifar100-10t-cil/der/adaml25e-4/shared/norm}{1.057}
\pndef{e13/cifar100-10t-cil/der/adaml25e-4/shared/normlast}{0.909}
\pndef{e13/cifar100-10t-cil/der/adaml25e-4/shared/normlastsd}{0.012}
\pndef{e13/cifar100-10t-cil/der/adaml25e-4/shared/normsd}{0.005}
\pndef{e13/cifar100-10t-cil/der/adaml25e-4/shared/probe}{66.0}
\pndef{e13/cifar100-10t-cil/der/adaml25e-4/shared/probesd}{1.6}
\pndef{e13/cifar100-10t-cil/der/adaml25e-4/shared/seeds}{4.9, 6.0, 5.4}
\pndef{e13/cifar100-10t-cil/der/adaml25e-4/shared/tilacc}{46.4}
\pndef{e13/cifar100-10t-cil/der/adaml25e-4/shared/tilaccsd}{2.1}
\pndef{e13/cifar100-10t-cil/der/adaml25e-4/shared_reinit/acc}{6.4}
\pndef{e13/cifar100-10t-cil/der/adaml25e-4/shared_reinit/accsd}{0.1}
\pndef{e13/cifar100-10t-cil/der/adaml25e-4/shared_reinit/cilnormratio}{1.561}
\pndef{e13/cifar100-10t-cil/der/adaml25e-4/shared_reinit/cilnormratiosd}{0.033}
\pndef{e13/cifar100-10t-cil/der/adaml25e-4/shared_reinit/cilrec}{100.0}
\pndef{e13/cifar100-10t-cil/der/adaml25e-4/shared_reinit/cilrecsd}{0.0}
\pndef{e13/cifar100-10t-cil/der/adaml25e-4/shared_reinit/cilrecwa}{0.0}
\pndef{e13/cifar100-10t-cil/der/adaml25e-4/shared_reinit/cilrecwasd}{0.0}
\pndef{e13/cifar100-10t-cil/der/adaml25e-4/shared_reinit/cilunit}{7.0}
\pndef{e13/cifar100-10t-cil/der/adaml25e-4/shared_reinit/cilunitsd}{0.4}
\pndef{e13/cifar100-10t-cil/der/adaml25e-4/shared_reinit/cilwa}{4.5}
\pndef{e13/cifar100-10t-cil/der/adaml25e-4/shared_reinit/cilwasd}{1.2}
\pndef{e13/cifar100-10t-cil/der/adaml25e-4/shared_reinit/drop}{66.7}
\pndef{e13/cifar100-10t-cil/der/adaml25e-4/shared_reinit/dropsd}{1.1}
\pndef{e13/cifar100-10t-cil/der/adaml25e-4/shared_reinit/jl}{66.4}
\pndef{e13/cifar100-10t-cil/der/adaml25e-4/shared_reinit/jlsd}{1.0}
\pndef{e13/cifar100-10t-cil/der/adaml25e-4/shared_reinit/n}{3}
\pndef{e13/cifar100-10t-cil/der/adaml25e-4/shared_reinit/norm}{1.045}
\pndef{e13/cifar100-10t-cil/der/adaml25e-4/shared_reinit/normlast}{0.917}
\pndef{e13/cifar100-10t-cil/der/adaml25e-4/shared_reinit/normlastsd}{0.011}
\pndef{e13/cifar100-10t-cil/der/adaml25e-4/shared_reinit/normsd}{0.008}
\pndef{e13/cifar100-10t-cil/der/adaml25e-4/shared_reinit/probe}{68.0}
\pndef{e13/cifar100-10t-cil/der/adaml25e-4/shared_reinit/probesd}{1.2}
\pndef{e13/cifar100-10t-cil/der/adaml25e-4/shared_reinit/seeds}{6.5, 6.6, 6.3}
\pndef{e13/cifar100-10t-cil/der/adaml25e-4/shared_reinit/tilacc}{47.8}
\pndef{e13/cifar100-10t-cil/der/adaml25e-4/shared_reinit/tilaccsd}{0.1}
\pndef{e13/cifar100-10t-cil/der/adamw0.05/shared/acc}{7.7}
\pndef{e13/cifar100-10t-cil/der/adamw0.05/shared/accsd}{0.1}
\pndef{e13/cifar100-10t-cil/der/adamw0.05/shared/cilnormratio}{1.636}
\pndef{e13/cifar100-10t-cil/der/adamw0.05/shared/cilnormratiosd}{0.004}
\pndef{e13/cifar100-10t-cil/der/adamw0.05/shared/cilrec}{100.0}
\pndef{e13/cifar100-10t-cil/der/adamw0.05/shared/cilrecsd}{0.0}
\pndef{e13/cifar100-10t-cil/der/adamw0.05/shared/cilrecwa}{0.0}
\pndef{e13/cifar100-10t-cil/der/adamw0.05/shared/cilrecwasd}{0.0}
\pndef{e13/cifar100-10t-cil/der/adamw0.05/shared/cilunit}{13.7}
\pndef{e13/cifar100-10t-cil/der/adamw0.05/shared/cilunitsd}{0.8}
\pndef{e13/cifar100-10t-cil/der/adamw0.05/shared/cilwa}{6.2}
\pndef{e13/cifar100-10t-cil/der/adamw0.05/shared/cilwasd}{0.4}
\pndef{e13/cifar100-10t-cil/der/adamw0.05/shared/drop}{70.6}
\pndef{e13/cifar100-10t-cil/der/adamw0.05/shared/dropsd}{0.3}
\pndef{e13/cifar100-10t-cil/der/adamw0.05/shared/jl}{71.3}
\pndef{e13/cifar100-10t-cil/der/adamw0.05/shared/jlsd}{0.1}
\pndef{e13/cifar100-10t-cil/der/adamw0.05/shared/n}{3}
\pndef{e13/cifar100-10t-cil/der/adamw0.05/shared/norm}{0.957}
\pndef{e13/cifar100-10t-cil/der/adamw0.05/shared/normlast}{0.934}
\pndef{e13/cifar100-10t-cil/der/adamw0.05/shared/normlastsd}{0.003}
\pndef{e13/cifar100-10t-cil/der/adamw0.05/shared/normsd}{0.004}
\pndef{e13/cifar100-10t-cil/der/adamw0.05/shared/probe}{73.8}
\pndef{e13/cifar100-10t-cil/der/adamw0.05/shared/probesd}{0.4}
\pndef{e13/cifar100-10t-cil/der/adamw0.05/shared/seeds}{7.8, 7.7, 7.6}
\pndef{e13/cifar100-10t-cil/der/adamw0.05/shared/tilacc}{62.5}
\pndef{e13/cifar100-10t-cil/der/adamw0.05/shared/tilaccsd}{0.6}
\pndef{e13/cifar100-10t-cil/der/adamw0.05/shared_reinit/acc}{7.6}
\pndef{e13/cifar100-10t-cil/der/adamw0.05/shared_reinit/accsd}{0.1}
\pndef{e13/cifar100-10t-cil/der/adamw0.05/shared_reinit/cilnormratio}{1.633}
\pndef{e13/cifar100-10t-cil/der/adamw0.05/shared_reinit/cilnormratiosd}{0.010}
\pndef{e13/cifar100-10t-cil/der/adamw0.05/shared_reinit/cilrec}{100.0}
\pndef{e13/cifar100-10t-cil/der/adamw0.05/shared_reinit/cilrecsd}{0.0}
\pndef{e13/cifar100-10t-cil/der/adamw0.05/shared_reinit/cilrecwa}{0.0}
\pndef{e13/cifar100-10t-cil/der/adamw0.05/shared_reinit/cilrecwasd}{0.0}
\pndef{e13/cifar100-10t-cil/der/adamw0.05/shared_reinit/cilunit}{13.6}
\pndef{e13/cifar100-10t-cil/der/adamw0.05/shared_reinit/cilunitsd}{1.2}
\pndef{e13/cifar100-10t-cil/der/adamw0.05/shared_reinit/cilwa}{5.9}
\pndef{e13/cifar100-10t-cil/der/adamw0.05/shared_reinit/cilwasd}{0.4}
\pndef{e13/cifar100-10t-cil/der/adamw0.05/shared_reinit/drop}{71.0}
\pndef{e13/cifar100-10t-cil/der/adamw0.05/shared_reinit/dropsd}{0.8}
\pndef{e13/cifar100-10t-cil/der/adamw0.05/shared_reinit/jl}{71.5}
\pndef{e13/cifar100-10t-cil/der/adamw0.05/shared_reinit/jlsd}{0.8}
\pndef{e13/cifar100-10t-cil/der/adamw0.05/shared_reinit/n}{3}
\pndef{e13/cifar100-10t-cil/der/adamw0.05/shared_reinit/norm}{0.959}
\pndef{e13/cifar100-10t-cil/der/adamw0.05/shared_reinit/normlast}{0.933}
\pndef{e13/cifar100-10t-cil/der/adamw0.05/shared_reinit/normlastsd}{0.006}
\pndef{e13/cifar100-10t-cil/der/adamw0.05/shared_reinit/normsd}{0.004}
\pndef{e13/cifar100-10t-cil/der/adamw0.05/shared_reinit/probe}{73.6}
\pndef{e13/cifar100-10t-cil/der/adamw0.05/shared_reinit/probesd}{0.4}
\pndef{e13/cifar100-10t-cil/der/adamw0.05/shared_reinit/seeds}{7.6, 7.7, 7.5}
\pndef{e13/cifar100-10t-cil/der/adamw0.05/shared_reinit/tilacc}{62.8}
\pndef{e13/cifar100-10t-cil/der/adamw0.05/shared_reinit/tilaccsd}{0.2}
\pndef{e13/cifar100-10t-cil/der/sgd1e-4/shared/acc}{7.4}
\pndef{e13/cifar100-10t-cil/der/sgd1e-4/shared/accsd}{0.0}
\pndef{e13/cifar100-10t-cil/der/sgd1e-4/shared/cilnormratio}{1.799}
\pndef{e13/cifar100-10t-cil/der/sgd1e-4/shared/cilnormratiosd}{0.049}
\pndef{e13/cifar100-10t-cil/der/sgd1e-4/shared/cilrec}{100.0}
\pndef{e13/cifar100-10t-cil/der/sgd1e-4/shared/cilrecsd}{0.0}
\pndef{e13/cifar100-10t-cil/der/sgd1e-4/shared/cilrecwa}{0.0}
\pndef{e13/cifar100-10t-cil/der/sgd1e-4/shared/cilrecwasd}{0.0}
\pndef{e13/cifar100-10t-cil/der/sgd1e-4/shared/cilunit}{14.8}
\pndef{e13/cifar100-10t-cil/der/sgd1e-4/shared/cilunitsd}{0.4}
\pndef{e13/cifar100-10t-cil/der/sgd1e-4/shared/cilwa}{5.4}
\pndef{e13/cifar100-10t-cil/der/sgd1e-4/shared/cilwasd}{0.2}
\pndef{e13/cifar100-10t-cil/der/sgd1e-4/shared/drop}{67.2}
\pndef{e13/cifar100-10t-cil/der/sgd1e-4/shared/dropsd}{1.1}
\pndef{e13/cifar100-10t-cil/der/sgd1e-4/shared/jl}{67.9}
\pndef{e13/cifar100-10t-cil/der/sgd1e-4/shared/jlsd}{1.0}
\pndef{e13/cifar100-10t-cil/der/sgd1e-4/shared/n}{3}
\pndef{e13/cifar100-10t-cil/der/sgd1e-4/shared/norm}{0.891}
\pndef{e13/cifar100-10t-cil/der/sgd1e-4/shared/normlast}{0.957}
\pndef{e13/cifar100-10t-cil/der/sgd1e-4/shared/normlastsd}{0.008}
\pndef{e13/cifar100-10t-cil/der/sgd1e-4/shared/normsd}{0.011}
\pndef{e13/cifar100-10t-cil/der/sgd1e-4/shared/probe}{67.8}
\pndef{e13/cifar100-10t-cil/der/sgd1e-4/shared/probesd}{0.6}
\pndef{e13/cifar100-10t-cil/der/sgd1e-4/shared/seeds}{7.4, 7.4, 7.4}
\pndef{e13/cifar100-10t-cil/der/sgd1e-4/shared/tilacc}{59.0}
\pndef{e13/cifar100-10t-cil/der/sgd1e-4/shared/tilaccsd}{1.0}
\pndef{e13/cifar100-10t-cil/der/sgd1e-4/shared_reinit/acc}{7.4}
\pndef{e13/cifar100-10t-cil/der/sgd1e-4/shared_reinit/accsd}{0.1}
\pndef{e13/cifar100-10t-cil/der/sgd1e-4/shared_reinit/cilnormratio}{1.794}
\pndef{e13/cifar100-10t-cil/der/sgd1e-4/shared_reinit/cilnormratiosd}{0.063}
\pndef{e13/cifar100-10t-cil/der/sgd1e-4/shared_reinit/cilrec}{100.0}
\pndef{e13/cifar100-10t-cil/der/sgd1e-4/shared_reinit/cilrecsd}{0.0}
\pndef{e13/cifar100-10t-cil/der/sgd1e-4/shared_reinit/cilrecwa}{0.0}
\pndef{e13/cifar100-10t-cil/der/sgd1e-4/shared_reinit/cilrecwasd}{0.0}
\pndef{e13/cifar100-10t-cil/der/sgd1e-4/shared_reinit/cilunit}{14.4}
\pndef{e13/cifar100-10t-cil/der/sgd1e-4/shared_reinit/cilunitsd}{0.5}
\pndef{e13/cifar100-10t-cil/der/sgd1e-4/shared_reinit/cilwa}{5.4}
\pndef{e13/cifar100-10t-cil/der/sgd1e-4/shared_reinit/cilwasd}{0.1}
\pndef{e13/cifar100-10t-cil/der/sgd1e-4/shared_reinit/drop}{67.5}
\pndef{e13/cifar100-10t-cil/der/sgd1e-4/shared_reinit/dropsd}{0.4}
\pndef{e13/cifar100-10t-cil/der/sgd1e-4/shared_reinit/jl}{68.2}
\pndef{e13/cifar100-10t-cil/der/sgd1e-4/shared_reinit/jlsd}{0.3}
\pndef{e13/cifar100-10t-cil/der/sgd1e-4/shared_reinit/n}{3}
\pndef{e13/cifar100-10t-cil/der/sgd1e-4/shared_reinit/norm}{0.887}
\pndef{e13/cifar100-10t-cil/der/sgd1e-4/shared_reinit/normlast}{0.958}
\pndef{e13/cifar100-10t-cil/der/sgd1e-4/shared_reinit/normlastsd}{0.006}
\pndef{e13/cifar100-10t-cil/der/sgd1e-4/shared_reinit/normsd}{0.011}
\pndef{e13/cifar100-10t-cil/der/sgd1e-4/shared_reinit/probe}{67.6}
\pndef{e13/cifar100-10t-cil/der/sgd1e-4/shared_reinit/probesd}{0.6}
\pndef{e13/cifar100-10t-cil/der/sgd1e-4/shared_reinit/seeds}{7.5, 7.4, 7.3}
\pndef{e13/cifar100-10t-cil/der/sgd1e-4/shared_reinit/tilacc}{58.9}
\pndef{e13/cifar100-10t-cil/der/sgd1e-4/shared_reinit/tilaccsd}{1.6}
\pndef{e13/cifar100-10t-cil/er/adam0/shared/acc}{35.6}
\pndef{e13/cifar100-10t-cil/er/adam0/shared/accsd}{1.6}
\pndef{e13/cifar100-10t-cil/er/adam0/shared/cilnormratio}{0.699}
\pndef{e13/cifar100-10t-cil/er/adam0/shared/cilnormratiosd}{0.018}
\pndef{e13/cifar100-10t-cil/er/adam0/shared/cilrec}{44.1}
\pndef{e13/cifar100-10t-cil/er/adam0/shared/cilrecsd}{3.8}
\pndef{e13/cifar100-10t-cil/er/adam0/shared/cilrecwa}{50.8}
\pndef{e13/cifar100-10t-cil/er/adam0/shared/cilrecwasd}{4.1}
\pndef{e13/cifar100-10t-cil/er/adam0/shared/cilunit}{31.2}
\pndef{e13/cifar100-10t-cil/er/adam0/shared/cilunitsd}{1.7}
\pndef{e13/cifar100-10t-cil/er/adam0/shared/cilwa}{32.3}
\pndef{e13/cifar100-10t-cil/er/adam0/shared/cilwasd}{1.6}
\pndef{e13/cifar100-10t-cil/er/adam0/shared/drop}{33.0}
\pndef{e13/cifar100-10t-cil/er/adam0/shared/dropsd}{4.8}
\pndef{e13/cifar100-10t-cil/er/adam0/shared/jl}{65.3}
\pndef{e13/cifar100-10t-cil/er/adam0/shared/jlsd}{3.7}
\pndef{e13/cifar100-10t-cil/er/adam0/shared/n}{10}
\pndef{e13/cifar100-10t-cil/er/adam0/shared/norm}{1.865}
\pndef{e13/cifar100-10t-cil/er/adam0/shared/normlast}{1.213}
\pndef{e13/cifar100-10t-cil/er/adam0/shared/normlastsd}{0.028}
\pndef{e13/cifar100-10t-cil/er/adam0/shared/normsd}{0.026}
\pndef{e13/cifar100-10t-cil/er/adam0/shared/probe}{82.6}
\pndef{e13/cifar100-10t-cil/er/adam0/shared/probesd}{0.6}
\pndef{e13/cifar100-10t-cil/er/adam0/shared/seeds}{34.5, 33.4, 36.0, 37.3, 35.7, 33.3, 37.2, 35.6, 35.2, 37.7}
\pndef{e13/cifar100-10t-cil/er/adam0/shared/tilacc}{80.1}
\pndef{e13/cifar100-10t-cil/er/adam0/shared/tilaccsd}{0.7}
\pndef{e13/cifar100-10t-cil/er/adam0/shared_reinit/acc}{35.7}
\pndef{e13/cifar100-10t-cil/er/adam0/shared_reinit/accsd}{1.3}
\pndef{e13/cifar100-10t-cil/er/adam0/shared_reinit/cilnormratio}{0.699}
\pndef{e13/cifar100-10t-cil/er/adam0/shared_reinit/cilnormratiosd}{0.017}
\pndef{e13/cifar100-10t-cil/er/adam0/shared_reinit/cilrec}{44.0}
\pndef{e13/cifar100-10t-cil/er/adam0/shared_reinit/cilrecsd}{3.8}
\pndef{e13/cifar100-10t-cil/er/adam0/shared_reinit/cilrecwa}{50.7}
\pndef{e13/cifar100-10t-cil/er/adam0/shared_reinit/cilrecwasd}{4.6}
\pndef{e13/cifar100-10t-cil/er/adam0/shared_reinit/cilunit}{31.3}
\pndef{e13/cifar100-10t-cil/er/adam0/shared_reinit/cilunitsd}{1.5}
\pndef{e13/cifar100-10t-cil/er/adam0/shared_reinit/cilwa}{32.3}
\pndef{e13/cifar100-10t-cil/er/adam0/shared_reinit/cilwasd}{1.6}
\pndef{e13/cifar100-10t-cil/er/adam0/shared_reinit/drop}{32.2}
\pndef{e13/cifar100-10t-cil/er/adam0/shared_reinit/dropsd}{5.4}
\pndef{e13/cifar100-10t-cil/er/adam0/shared_reinit/jl}{64.7}
\pndef{e13/cifar100-10t-cil/er/adam0/shared_reinit/jlsd}{4.4}
\pndef{e13/cifar100-10t-cil/er/adam0/shared_reinit/n}{10}
\pndef{e13/cifar100-10t-cil/er/adam0/shared_reinit/norm}{1.868}
\pndef{e13/cifar100-10t-cil/er/adam0/shared_reinit/normlast}{1.226}
\pndef{e13/cifar100-10t-cil/er/adam0/shared_reinit/normlastsd}{0.028}
\pndef{e13/cifar100-10t-cil/er/adam0/shared_reinit/normsd}{0.022}
\pndef{e13/cifar100-10t-cil/er/adam0/shared_reinit/probe}{82.6}
\pndef{e13/cifar100-10t-cil/er/adam0/shared_reinit/probesd}{0.9}
\pndef{e13/cifar100-10t-cil/er/adam0/shared_reinit/seeds}{35.1, 34.8, 36.3, 36.9, 37.0, 33.8, 36.4, 36.0, 33.8, 37.3}
\pndef{e13/cifar100-10t-cil/er/adam0/shared_reinit/tilacc}{79.9}
\pndef{e13/cifar100-10t-cil/er/adam0/shared_reinit/tilaccsd}{0.8}
\pndef{e13/cifar100-10t-cil/er/adaml21e-4/shared/acc}{27.0}
\pndef{e13/cifar100-10t-cil/er/adaml21e-4/shared/accsd}{1.7}
\pndef{e13/cifar100-10t-cil/er/adaml21e-4/shared/cilnormratio}{0.751}
\pndef{e13/cifar100-10t-cil/er/adaml21e-4/shared/cilnormratiosd}{0.023}
\pndef{e13/cifar100-10t-cil/er/adaml21e-4/shared/cilrec}{58.9}
\pndef{e13/cifar100-10t-cil/er/adaml21e-4/shared/cilrecsd}{3.8}
\pndef{e13/cifar100-10t-cil/er/adaml21e-4/shared/cilrecwa}{66.2}
\pndef{e13/cifar100-10t-cil/er/adaml21e-4/shared/cilrecwasd}{3.2}
\pndef{e13/cifar100-10t-cil/er/adaml21e-4/shared/cilunit}{22.4}
\pndef{e13/cifar100-10t-cil/er/adaml21e-4/shared/cilunitsd}{1.5}
\pndef{e13/cifar100-10t-cil/er/adaml21e-4/shared/cilwa}{23.8}
\pndef{e13/cifar100-10t-cil/er/adaml21e-4/shared/cilwasd}{1.5}
\pndef{e13/cifar100-10t-cil/er/adaml21e-4/shared/drop}{43.3}
\pndef{e13/cifar100-10t-cil/er/adaml21e-4/shared/dropsd}{3.6}
\pndef{e13/cifar100-10t-cil/er/adaml21e-4/shared/jl}{65.9}
\pndef{e13/cifar100-10t-cil/er/adaml21e-4/shared/jlsd}{2.8}
\pndef{e13/cifar100-10t-cil/er/adaml21e-4/shared/n}{10}
\pndef{e13/cifar100-10t-cil/er/adaml21e-4/shared/norm}{2.045}
\pndef{e13/cifar100-10t-cil/er/adaml21e-4/shared/normlast}{1.284}
\pndef{e13/cifar100-10t-cil/er/adaml21e-4/shared/normlastsd}{0.047}
\pndef{e13/cifar100-10t-cil/er/adaml21e-4/shared/normsd}{0.036}
\pndef{e13/cifar100-10t-cil/er/adaml21e-4/shared/probe}{80.5}
\pndef{e13/cifar100-10t-cil/er/adaml21e-4/shared/probesd}{0.8}
\pndef{e13/cifar100-10t-cil/er/adaml21e-4/shared/seeds}{27.8, 26.2, 24.3, 27.0, 28.6, 23.7, 27.4, 28.7, 28.5, 27.3}
\pndef{e13/cifar100-10t-cil/er/adaml21e-4/shared/tilacc}{75.8}
\pndef{e13/cifar100-10t-cil/er/adaml21e-4/shared/tilaccsd}{1.1}
\pndef{e13/cifar100-10t-cil/er/adaml21e-4/shared_reinit/acc}{31.7}
\pndef{e13/cifar100-10t-cil/er/adaml21e-4/shared_reinit/accsd}{2.1}
\pndef{e13/cifar100-10t-cil/er/adaml21e-4/shared_reinit/cilnormratio}{0.753}
\pndef{e13/cifar100-10t-cil/er/adaml21e-4/shared_reinit/cilnormratiosd}{0.015}
\pndef{e13/cifar100-10t-cil/er/adaml21e-4/shared_reinit/cilrec}{51.8}
\pndef{e13/cifar100-10t-cil/er/adaml21e-4/shared_reinit/cilrecsd}{4.2}
\pndef{e13/cifar100-10t-cil/er/adaml21e-4/shared_reinit/cilrecwa}{57.7}
\pndef{e13/cifar100-10t-cil/er/adaml21e-4/shared_reinit/cilrecwasd}{4.0}
\pndef{e13/cifar100-10t-cil/er/adaml21e-4/shared_reinit/cilunit}{27.9}
\pndef{e13/cifar100-10t-cil/er/adaml21e-4/shared_reinit/cilunitsd}{2.2}
\pndef{e13/cifar100-10t-cil/er/adaml21e-4/shared_reinit/cilwa}{29.0}
\pndef{e13/cifar100-10t-cil/er/adaml21e-4/shared_reinit/cilwasd}{2.1}
\pndef{e13/cifar100-10t-cil/er/adaml21e-4/shared_reinit/drop}{36.7}
\pndef{e13/cifar100-10t-cil/er/adaml21e-4/shared_reinit/dropsd}{4.5}
\pndef{e13/cifar100-10t-cil/er/adaml21e-4/shared_reinit/jl}{64.7}
\pndef{e13/cifar100-10t-cil/er/adaml21e-4/shared_reinit/jlsd}{3.6}
\pndef{e13/cifar100-10t-cil/er/adaml21e-4/shared_reinit/n}{10}
\pndef{e13/cifar100-10t-cil/er/adaml21e-4/shared_reinit/norm}{1.881}
\pndef{e13/cifar100-10t-cil/er/adaml21e-4/shared_reinit/normlast}{1.235}
\pndef{e13/cifar100-10t-cil/er/adaml21e-4/shared_reinit/normlastsd}{0.031}
\pndef{e13/cifar100-10t-cil/er/adaml21e-4/shared_reinit/normsd}{0.029}
\pndef{e13/cifar100-10t-cil/er/adaml21e-4/shared_reinit/probe}{82.1}
\pndef{e13/cifar100-10t-cil/er/adaml21e-4/shared_reinit/probesd}{0.7}
\pndef{e13/cifar100-10t-cil/er/adaml21e-4/shared_reinit/seeds}{34.1, 30.9, 28.8, 33.2, 32.9, 29.3, 30.3, 35.1, 30.3, 32.1}
\pndef{e13/cifar100-10t-cil/er/adaml21e-4/shared_reinit/tilacc}{78.2}
\pndef{e13/cifar100-10t-cil/er/adaml21e-4/shared_reinit/tilaccsd}{1.1}
\pndef{e13/cifar100-10t-cil/er/adaml25e-4/shared/acc}{14.7}
\pndef{e13/cifar100-10t-cil/er/adaml25e-4/shared/accsd}{1.9}
\pndef{e13/cifar100-10t-cil/er/adaml25e-4/shared/cilnormratio}{0.881}
\pndef{e13/cifar100-10t-cil/er/adaml25e-4/shared/cilnormratiosd}{0.027}
\pndef{e13/cifar100-10t-cil/er/adaml25e-4/shared/cilrec}{83.0}
\pndef{e13/cifar100-10t-cil/er/adaml25e-4/shared/cilrecsd}{4.4}
\pndef{e13/cifar100-10t-cil/er/adaml25e-4/shared/cilrecwa}{86.0}
\pndef{e13/cifar100-10t-cil/er/adaml25e-4/shared/cilrecwasd}{3.5}
\pndef{e13/cifar100-10t-cil/er/adaml25e-4/shared/cilunit}{12.3}
\pndef{e13/cifar100-10t-cil/er/adaml25e-4/shared/cilunitsd}{1.3}
\pndef{e13/cifar100-10t-cil/er/adaml25e-4/shared/cilwa}{13.6}
\pndef{e13/cifar100-10t-cil/er/adaml25e-4/shared/cilwasd}{1.6}
\pndef{e13/cifar100-10t-cil/er/adaml25e-4/shared/drop}{57.6}
\pndef{e13/cifar100-10t-cil/er/adaml25e-4/shared/dropsd}{2.3}
\pndef{e13/cifar100-10t-cil/er/adaml25e-4/shared/jl}{66.5}
\pndef{e13/cifar100-10t-cil/er/adaml25e-4/shared/jlsd}{1.8}
\pndef{e13/cifar100-10t-cil/er/adaml25e-4/shared/n}{10}
\pndef{e13/cifar100-10t-cil/er/adaml25e-4/shared/norm}{1.944}
\pndef{e13/cifar100-10t-cil/er/adaml25e-4/shared/normlast}{1.291}
\pndef{e13/cifar100-10t-cil/er/adaml25e-4/shared/normlastsd}{0.050}
\pndef{e13/cifar100-10t-cil/er/adaml25e-4/shared/normsd}{0.048}
\pndef{e13/cifar100-10t-cil/er/adaml25e-4/shared/probe}{75.5}
\pndef{e13/cifar100-10t-cil/er/adaml25e-4/shared/probesd}{1.0}
\pndef{e13/cifar100-10t-cil/er/adaml25e-4/shared/seeds}{16.4, 13.6, 13.4, 14.1, 18.7, 12.0, 14.7, 14.7, 13.5, 15.6}
\pndef{e13/cifar100-10t-cil/er/adaml25e-4/shared/tilacc}{67.1}
\pndef{e13/cifar100-10t-cil/er/adaml25e-4/shared/tilaccsd}{1.7}
\pndef{e13/cifar100-10t-cil/er/adaml25e-4/shared_reinit/acc}{18.8}
\pndef{e13/cifar100-10t-cil/er/adaml25e-4/shared_reinit/accsd}{3.6}
\pndef{e13/cifar100-10t-cil/er/adaml25e-4/shared_reinit/cilnormratio}{0.883}
\pndef{e13/cifar100-10t-cil/er/adaml25e-4/shared_reinit/cilnormratiosd}{0.036}
\pndef{e13/cifar100-10t-cil/er/adaml25e-4/shared_reinit/cilrec}{75.1}
\pndef{e13/cifar100-10t-cil/er/adaml25e-4/shared_reinit/cilrecsd}{6.5}
\pndef{e13/cifar100-10t-cil/er/adaml25e-4/shared_reinit/cilrecwa}{78.3}
\pndef{e13/cifar100-10t-cil/er/adaml25e-4/shared_reinit/cilrecwasd}{5.0}
\pndef{e13/cifar100-10t-cil/er/adaml25e-4/shared_reinit/cilunit}{16.3}
\pndef{e13/cifar100-10t-cil/er/adaml25e-4/shared_reinit/cilunitsd}{2.7}
\pndef{e13/cifar100-10t-cil/er/adaml25e-4/shared_reinit/cilwa}{17.6}
\pndef{e13/cifar100-10t-cil/er/adaml25e-4/shared_reinit/cilwasd}{2.9}
\pndef{e13/cifar100-10t-cil/er/adaml25e-4/shared_reinit/drop}{54.2}
\pndef{e13/cifar100-10t-cil/er/adaml25e-4/shared_reinit/dropsd}{3.6}
\pndef{e13/cifar100-10t-cil/er/adaml25e-4/shared_reinit/jl}{67.6}
\pndef{e13/cifar100-10t-cil/er/adaml25e-4/shared_reinit/jlsd}{1.3}
\pndef{e13/cifar100-10t-cil/er/adaml25e-4/shared_reinit/n}{10}
\pndef{e13/cifar100-10t-cil/er/adaml25e-4/shared_reinit/norm}{1.780}
\pndef{e13/cifar100-10t-cil/er/adaml25e-4/shared_reinit/normlast}{1.228}
\pndef{e13/cifar100-10t-cil/er/adaml25e-4/shared_reinit/normlastsd}{0.022}
\pndef{e13/cifar100-10t-cil/er/adaml25e-4/shared_reinit/normsd}{0.037}
\pndef{e13/cifar100-10t-cil/er/adaml25e-4/shared_reinit/probe}{77.6}
\pndef{e13/cifar100-10t-cil/er/adaml25e-4/shared_reinit/probesd}{1.2}
\pndef{e13/cifar100-10t-cil/er/adaml25e-4/shared_reinit/seeds}{22.9, 20.9, 14.7, 15.0, 21.9, 14.9, 17.9, 23.4, 15.4, 21.0}
\pndef{e13/cifar100-10t-cil/er/adaml25e-4/shared_reinit/tilacc}{70.8}
\pndef{e13/cifar100-10t-cil/er/adaml25e-4/shared_reinit/tilaccsd}{2.5}
\pndef{e13/cifar100-10t-cil/er/adamw0.05/shared/acc}{35.0}
\pndef{e13/cifar100-10t-cil/er/adamw0.05/shared/accsd}{1.6}
\pndef{e13/cifar100-10t-cil/er/adamw0.05/shared/cilnormratio}{0.703}
\pndef{e13/cifar100-10t-cil/er/adamw0.05/shared/cilnormratiosd}{0.021}
\pndef{e13/cifar100-10t-cil/er/adamw0.05/shared/cilrec}{45.5}
\pndef{e13/cifar100-10t-cil/er/adamw0.05/shared/cilrecsd}{4.0}
\pndef{e13/cifar100-10t-cil/er/adamw0.05/shared/cilrecwa}{52.5}
\pndef{e13/cifar100-10t-cil/er/adamw0.05/shared/cilrecwasd}{4.5}
\pndef{e13/cifar100-10t-cil/er/adamw0.05/shared/cilunit}{30.5}
\pndef{e13/cifar100-10t-cil/er/adamw0.05/shared/cilunitsd}{2.0}
\pndef{e13/cifar100-10t-cil/er/adamw0.05/shared/cilwa}{31.5}
\pndef{e13/cifar100-10t-cil/er/adamw0.05/shared/cilwasd}{1.8}
\pndef{e13/cifar100-10t-cil/er/adamw0.05/shared/drop}{33.9}
\pndef{e13/cifar100-10t-cil/er/adamw0.05/shared/dropsd}{3.5}
\pndef{e13/cifar100-10t-cil/er/adamw0.05/shared/jl}{65.5}
\pndef{e13/cifar100-10t-cil/er/adamw0.05/shared/jlsd}{2.6}
\pndef{e13/cifar100-10t-cil/er/adamw0.05/shared/n}{10}
\pndef{e13/cifar100-10t-cil/er/adamw0.05/shared/norm}{1.871}
\pndef{e13/cifar100-10t-cil/er/adamw0.05/shared/normlast}{1.223}
\pndef{e13/cifar100-10t-cil/er/adamw0.05/shared/normlastsd}{0.020}
\pndef{e13/cifar100-10t-cil/er/adamw0.05/shared/normsd}{0.028}
\pndef{e13/cifar100-10t-cil/er/adamw0.05/shared/probe}{82.6}
\pndef{e13/cifar100-10t-cil/er/adamw0.05/shared/probesd}{0.6}
\pndef{e13/cifar100-10t-cil/er/adamw0.05/shared/seeds}{32.8, 33.7, 34.3, 37.2, 35.6, 33.9, 36.7, 34.4, 33.9, 37.5}
\pndef{e13/cifar100-10t-cil/er/adamw0.05/shared/tilacc}{79.8}
\pndef{e13/cifar100-10t-cil/er/adamw0.05/shared/tilaccsd}{1.0}
\pndef{e13/cifar100-10t-cil/er/adamw0.05/shared_reinit/acc}{35.0}
\pndef{e13/cifar100-10t-cil/er/adamw0.05/shared_reinit/accsd}{1.4}
\pndef{e13/cifar100-10t-cil/er/adamw0.05/shared_reinit/cilnormratio}{0.704}
\pndef{e13/cifar100-10t-cil/er/adamw0.05/shared_reinit/cilnormratiosd}{0.014}
\pndef{e13/cifar100-10t-cil/er/adamw0.05/shared_reinit/cilrec}{45.5}
\pndef{e13/cifar100-10t-cil/er/adamw0.05/shared_reinit/cilrecsd}{3.2}
\pndef{e13/cifar100-10t-cil/er/adamw0.05/shared_reinit/cilrecwa}{52.8}
\pndef{e13/cifar100-10t-cil/er/adamw0.05/shared_reinit/cilrecwasd}{3.7}
\pndef{e13/cifar100-10t-cil/er/adamw0.05/shared_reinit/cilunit}{30.2}
\pndef{e13/cifar100-10t-cil/er/adamw0.05/shared_reinit/cilunitsd}{1.5}
\pndef{e13/cifar100-10t-cil/er/adamw0.05/shared_reinit/cilwa}{31.2}
\pndef{e13/cifar100-10t-cil/er/adamw0.05/shared_reinit/cilwasd}{1.3}
\pndef{e13/cifar100-10t-cil/er/adamw0.05/shared_reinit/drop}{33.8}
\pndef{e13/cifar100-10t-cil/er/adamw0.05/shared_reinit/dropsd}{3.8}
\pndef{e13/cifar100-10t-cil/er/adamw0.05/shared_reinit/jl}{65.4}
\pndef{e13/cifar100-10t-cil/er/adamw0.05/shared_reinit/jlsd}{3.2}
\pndef{e13/cifar100-10t-cil/er/adamw0.05/shared_reinit/n}{10}
\pndef{e13/cifar100-10t-cil/er/adamw0.05/shared_reinit/norm}{1.865}
\pndef{e13/cifar100-10t-cil/er/adamw0.05/shared_reinit/normlast}{1.222}
\pndef{e13/cifar100-10t-cil/er/adamw0.05/shared_reinit/normlastsd}{0.022}
\pndef{e13/cifar100-10t-cil/er/adamw0.05/shared_reinit/normsd}{0.017}
\pndef{e13/cifar100-10t-cil/er/adamw0.05/shared_reinit/probe}{82.9}
\pndef{e13/cifar100-10t-cil/er/adamw0.05/shared_reinit/probesd}{0.5}
\pndef{e13/cifar100-10t-cil/er/adamw0.05/shared_reinit/seeds}{33.6, 33.0, 35.4, 35.6, 35.9, 34.3, 34.7, 36.5, 33.4, 37.0}
\pndef{e13/cifar100-10t-cil/er/adamw0.05/shared_reinit/tilacc}{79.8}
\pndef{e13/cifar100-10t-cil/er/adamw0.05/shared_reinit/tilaccsd}{0.8}
\pndef{e13/cifar100-10t-cil/er/sgd1e-4/shared/acc}{31.1}
\pndef{e13/cifar100-10t-cil/er/sgd1e-4/shared/accsd}{1.1}
\pndef{e13/cifar100-10t-cil/er/sgd1e-4/shared/cilnormratio}{0.872}
\pndef{e13/cifar100-10t-cil/er/sgd1e-4/shared/cilnormratiosd}{0.014}
\pndef{e13/cifar100-10t-cil/er/sgd1e-4/shared/cilrec}{51.2}
\pndef{e13/cifar100-10t-cil/er/sgd1e-4/shared/cilrecsd}{1.5}
\pndef{e13/cifar100-10t-cil/er/sgd1e-4/shared/cilrecwa}{66.4}
\pndef{e13/cifar100-10t-cil/er/sgd1e-4/shared/cilrecwasd}{2.2}
\pndef{e13/cifar100-10t-cil/er/sgd1e-4/shared/cilunit}{23.7}
\pndef{e13/cifar100-10t-cil/er/sgd1e-4/shared/cilunitsd}{0.9}
\pndef{e13/cifar100-10t-cil/er/sgd1e-4/shared/cilwa}{25.8}
\pndef{e13/cifar100-10t-cil/er/sgd1e-4/shared/cilwasd}{0.9}
\pndef{e13/cifar100-10t-cil/er/sgd1e-4/shared/drop}{35.4}
\pndef{e13/cifar100-10t-cil/er/sgd1e-4/shared/dropsd}{2.1}
\pndef{e13/cifar100-10t-cil/er/sgd1e-4/shared/jl}{62.9}
\pndef{e13/cifar100-10t-cil/er/sgd1e-4/shared/jlsd}{1.4}
\pndef{e13/cifar100-10t-cil/er/sgd1e-4/shared/n}{10}
\pndef{e13/cifar100-10t-cil/er/sgd1e-4/shared/norm}{1.312}
\pndef{e13/cifar100-10t-cil/er/sgd1e-4/shared/normlast}{1.015}
\pndef{e13/cifar100-10t-cil/er/sgd1e-4/shared/normlastsd}{0.014}
\pndef{e13/cifar100-10t-cil/er/sgd1e-4/shared/normsd}{0.014}
\pndef{e13/cifar100-10t-cil/er/sgd1e-4/shared/probe}{78.5}
\pndef{e13/cifar100-10t-cil/er/sgd1e-4/shared/probesd}{0.6}
\pndef{e13/cifar100-10t-cil/er/sgd1e-4/shared/seeds}{30.0, 30.2, 32.5, 31.6, 32.6, 29.0, 31.2, 31.8, 30.7, 30.9}
\pndef{e13/cifar100-10t-cil/er/sgd1e-4/shared/tilacc}{76.9}
\pndef{e13/cifar100-10t-cil/er/sgd1e-4/shared/tilaccsd}{0.7}
\pndef{e13/cifar100-10t-cil/er/sgd1e-4/shared_reinit/acc}{30.8}
\pndef{e13/cifar100-10t-cil/er/sgd1e-4/shared_reinit/accsd}{0.9}
\pndef{e13/cifar100-10t-cil/er/sgd1e-4/shared_reinit/cilnormratio}{0.871}
\pndef{e13/cifar100-10t-cil/er/sgd1e-4/shared_reinit/cilnormratiosd}{0.012}
\pndef{e13/cifar100-10t-cil/er/sgd1e-4/shared_reinit/cilrec}{51.3}
\pndef{e13/cifar100-10t-cil/er/sgd1e-4/shared_reinit/cilrecsd}{1.0}
\pndef{e13/cifar100-10t-cil/er/sgd1e-4/shared_reinit/cilrecwa}{66.3}
\pndef{e13/cifar100-10t-cil/er/sgd1e-4/shared_reinit/cilrecwasd}{2.1}
\pndef{e13/cifar100-10t-cil/er/sgd1e-4/shared_reinit/cilunit}{23.4}
\pndef{e13/cifar100-10t-cil/er/sgd1e-4/shared_reinit/cilunitsd}{0.8}
\pndef{e13/cifar100-10t-cil/er/sgd1e-4/shared_reinit/cilwa}{25.7}
\pndef{e13/cifar100-10t-cil/er/sgd1e-4/shared_reinit/cilwasd}{0.8}
\pndef{e13/cifar100-10t-cil/er/sgd1e-4/shared_reinit/drop}{35.3}
\pndef{e13/cifar100-10t-cil/er/sgd1e-4/shared_reinit/dropsd}{2.3}
\pndef{e13/cifar100-10t-cil/er/sgd1e-4/shared_reinit/jl}{62.5}
\pndef{e13/cifar100-10t-cil/er/sgd1e-4/shared_reinit/jlsd}{2.3}
\pndef{e13/cifar100-10t-cil/er/sgd1e-4/shared_reinit/n}{10}
\pndef{e13/cifar100-10t-cil/er/sgd1e-4/shared_reinit/norm}{1.307}
\pndef{e13/cifar100-10t-cil/er/sgd1e-4/shared_reinit/normlast}{1.015}
\pndef{e13/cifar100-10t-cil/er/sgd1e-4/shared_reinit/normlastsd}{0.012}
\pndef{e13/cifar100-10t-cil/er/sgd1e-4/shared_reinit/normsd}{0.016}
\pndef{e13/cifar100-10t-cil/er/sgd1e-4/shared_reinit/probe}{78.3}
\pndef{e13/cifar100-10t-cil/er/sgd1e-4/shared_reinit/probesd}{0.6}
\pndef{e13/cifar100-10t-cil/er/sgd1e-4/shared_reinit/seeds}{30.2, 28.9, 31.8, 31.4, 31.6, 31.0, 29.8, 30.7, 31.1, 31.4}
\pndef{e13/cifar100-10t-cil/er/sgd1e-4/shared_reinit/tilacc}{76.6}
\pndef{e13/cifar100-10t-cil/er/sgd1e-4/shared_reinit/tilaccsd}{0.7}
\pndef{e13/cifar100-10t/der/adam0/shared/acc}{75.8}
\pndef{e13/cifar100-10t/der/adam0/shared/accsd}{0.7}
\pndef{e13/cifar100-10t/der/adam0/shared/drop}{2.6}
\pndef{e13/cifar100-10t/der/adam0/shared/dropsd}{0.5}
\pndef{e13/cifar100-10t/der/adam0/shared/jl}{78.1}
\pndef{e13/cifar100-10t/der/adam0/shared/jlsd}{0.5}
\pndef{e13/cifar100-10t/der/adam0/shared/n}{5}
\pndef{e13/cifar100-10t/der/adam0/shared/norm}{1.294}
\pndef{e13/cifar100-10t/der/adam0/shared/normlast}{1.094}
\pndef{e13/cifar100-10t/der/adam0/shared/normlastsd}{0.009}
\pndef{e13/cifar100-10t/der/adam0/shared/normsd}{0.013}
\pndef{e13/cifar100-10t/der/adam0/shared/probe}{80.0}
\pndef{e13/cifar100-10t/der/adam0/shared/probesd}{0.8}
\pndef{e13/cifar100-10t/der/adam0/shared/seeds}{74.9, 75.7, 76.1, 75.5, 76.8}
\pndef{e13/cifar100-10t/der/adaml21e-4/shared/acc}{71.1}
\pndef{e13/cifar100-10t/der/adaml21e-4/shared/accsd}{0.6}
\pndef{e13/cifar100-10t/der/adaml21e-4/shared/drop}{5.4}
\pndef{e13/cifar100-10t/der/adaml21e-4/shared/dropsd}{0.7}
\pndef{e13/cifar100-10t/der/adaml21e-4/shared/jl}{76.0}
\pndef{e13/cifar100-10t/der/adaml21e-4/shared/jlsd}{0.4}
\pndef{e13/cifar100-10t/der/adaml21e-4/shared/n}{5}
\pndef{e13/cifar100-10t/der/adaml21e-4/shared/norm}{1.426}
\pndef{e13/cifar100-10t/der/adaml21e-4/shared/normlast}{1.166}
\pndef{e13/cifar100-10t/der/adaml21e-4/shared/normlastsd}{0.021}
\pndef{e13/cifar100-10t/der/adaml21e-4/shared/normsd}{0.017}
\pndef{e13/cifar100-10t/der/adaml21e-4/shared/probe}{77.6}
\pndef{e13/cifar100-10t/der/adaml21e-4/shared/probesd}{0.4}
\pndef{e13/cifar100-10t/der/adaml21e-4/shared/seeds}{71.4, 70.8, 70.3, 71.1, 71.9}
\pndef{e13/cifar100-10t/der/adaml25e-4/shared/acc}{65.6}
\pndef{e13/cifar100-10t/der/adaml25e-4/shared/accsd}{1.2}
\pndef{e13/cifar100-10t/der/adaml25e-4/shared/drop}{8.6}
\pndef{e13/cifar100-10t/der/adaml25e-4/shared/dropsd}{0.7}
\pndef{e13/cifar100-10t/der/adaml25e-4/shared/jl}{73.3}
\pndef{e13/cifar100-10t/der/adaml25e-4/shared/jlsd}{0.8}
\pndef{e13/cifar100-10t/der/adaml25e-4/shared/n}{5}
\pndef{e13/cifar100-10t/der/adaml25e-4/shared/norm}{1.632}
\pndef{e13/cifar100-10t/der/adaml25e-4/shared/normlast}{1.184}
\pndef{e13/cifar100-10t/der/adaml25e-4/shared/normlastsd}{0.038}
\pndef{e13/cifar100-10t/der/adaml25e-4/shared/normsd}{0.024}
\pndef{e13/cifar100-10t/der/adaml25e-4/shared/probe}{74.2}
\pndef{e13/cifar100-10t/der/adaml25e-4/shared/probesd}{0.6}
\pndef{e13/cifar100-10t/der/adaml25e-4/shared/seeds}{64.2, 66.5, 65.3, 64.9, 67.1}
\pndef{e13/cifar100-10t/der/adamw0.05/shared/acc}{75.4}
\pndef{e13/cifar100-10t/der/adamw0.05/shared/accsd}{0.5}
\pndef{e13/cifar100-10t/der/adamw0.05/shared/drop}{2.9}
\pndef{e13/cifar100-10t/der/adamw0.05/shared/dropsd}{0.6}
\pndef{e13/cifar100-10t/der/adamw0.05/shared/jl}{78.0}
\pndef{e13/cifar100-10t/der/adamw0.05/shared/jlsd}{0.2}
\pndef{e13/cifar100-10t/der/adamw0.05/shared/n}{5}
\pndef{e13/cifar100-10t/der/adamw0.05/shared/norm}{1.292}
\pndef{e13/cifar100-10t/der/adamw0.05/shared/normlast}{1.099}
\pndef{e13/cifar100-10t/der/adamw0.05/shared/normlastsd}{0.010}
\pndef{e13/cifar100-10t/der/adamw0.05/shared/normsd}{0.013}
\pndef{e13/cifar100-10t/der/adamw0.05/shared/probe}{79.5}
\pndef{e13/cifar100-10t/der/adamw0.05/shared/probesd}{0.3}
\pndef{e13/cifar100-10t/der/adamw0.05/shared/seeds}{74.8, 74.9, 75.7, 75.9, 75.8}
\pndef{e13/cifar100-10t/der/sgd1e-4/shared/acc}{72.5}
\pndef{e13/cifar100-10t/der/sgd1e-4/shared/accsd}{0.9}
\pndef{e13/cifar100-10t/der/sgd1e-4/shared/drop}{2.1}
\pndef{e13/cifar100-10t/der/sgd1e-4/shared/dropsd}{0.5}
\pndef{e13/cifar100-10t/der/sgd1e-4/shared/jl}{74.4}
\pndef{e13/cifar100-10t/der/sgd1e-4/shared/jlsd}{0.6}
\pndef{e13/cifar100-10t/der/sgd1e-4/shared/n}{5}
\pndef{e13/cifar100-10t/der/sgd1e-4/shared/norm}{1.060}
\pndef{e13/cifar100-10t/der/sgd1e-4/shared/normlast}{1.018}
\pndef{e13/cifar100-10t/der/sgd1e-4/shared/normlastsd}{0.014}
\pndef{e13/cifar100-10t/der/sgd1e-4/shared/normsd}{0.001}
\pndef{e13/cifar100-10t/der/sgd1e-4/shared/probe}{74.3}
\pndef{e13/cifar100-10t/der/sgd1e-4/shared/probesd}{0.6}
\pndef{e13/cifar100-10t/der/sgd1e-4/shared/seeds}{71.3, 72.1, 73.5, 73.3, 72.5}
\pndef{e13/cifar100-10t/er/adam0/shared/acc}{75.9}
\pndef{e13/cifar100-10t/er/adam0/shared/accsd}{1.0}
\pndef{e13/cifar100-10t/er/adam0/shared/drop}{3.6}
\pndef{e13/cifar100-10t/er/adam0/shared/dropsd}{1.0}
\pndef{e13/cifar100-10t/er/adam0/shared/jl}{79.1}
\pndef{e13/cifar100-10t/er/adam0/shared/jlsd}{0.6}
\pndef{e13/cifar100-10t/er/adam0/shared/n}{5}
\pndef{e13/cifar100-10t/er/adam0/shared/norm}{1.700}
\pndef{e13/cifar100-10t/er/adam0/shared/normlast}{1.147}
\pndef{e13/cifar100-10t/er/adam0/shared/normlastsd}{0.035}
\pndef{e13/cifar100-10t/er/adam0/shared/normsd}{0.026}
\pndef{e13/cifar100-10t/er/adam0/shared/probe}{80.3}
\pndef{e13/cifar100-10t/er/adam0/shared/probesd}{0.7}
\pndef{e13/cifar100-10t/er/adam0/shared/seeds}{74.9, 75.6, 75.4, 77.5, 75.9}
\pndef{e13/cifar100-10t/er/adaml21e-4/shared/acc}{71.7}
\pndef{e13/cifar100-10t/er/adaml21e-4/shared/accsd}{0.7}
\pndef{e13/cifar100-10t/er/adaml21e-4/shared/drop}{5.9}
\pndef{e13/cifar100-10t/er/adaml21e-4/shared/dropsd}{0.8}
\pndef{e13/cifar100-10t/er/adaml21e-4/shared/jl}{77.1}
\pndef{e13/cifar100-10t/er/adaml21e-4/shared/jlsd}{0.4}
\pndef{e13/cifar100-10t/er/adaml21e-4/shared/n}{5}
\pndef{e13/cifar100-10t/er/adaml21e-4/shared/norm}{1.789}
\pndef{e13/cifar100-10t/er/adaml21e-4/shared/normlast}{1.164}
\pndef{e13/cifar100-10t/er/adaml21e-4/shared/normlastsd}{0.074}
\pndef{e13/cifar100-10t/er/adaml21e-4/shared/normsd}{0.030}
\pndef{e13/cifar100-10t/er/adaml21e-4/shared/probe}{78.3}
\pndef{e13/cifar100-10t/er/adaml21e-4/shared/probesd}{0.4}
\pndef{e13/cifar100-10t/er/adaml21e-4/shared/seeds}{71.6, 71.3, 71.5, 71.2, 73.0}
\pndef{e13/cifar100-10t/er/adaml25e-4/shared/acc}{62.5}
\pndef{e13/cifar100-10t/er/adaml25e-4/shared/accsd}{1.4}
\pndef{e13/cifar100-10t/er/adaml25e-4/shared/drop}{12.5}
\pndef{e13/cifar100-10t/er/adaml25e-4/shared/dropsd}{1.2}
\pndef{e13/cifar100-10t/er/adaml25e-4/shared/jl}{73.7}
\pndef{e13/cifar100-10t/er/adaml25e-4/shared/jlsd}{1.3}
\pndef{e13/cifar100-10t/er/adaml25e-4/shared/n}{5}
\pndef{e13/cifar100-10t/er/adaml25e-4/shared/norm}{1.694}
\pndef{e13/cifar100-10t/er/adaml25e-4/shared/normlast}{1.105}
\pndef{e13/cifar100-10t/er/adaml25e-4/shared/normlastsd}{0.039}
\pndef{e13/cifar100-10t/er/adaml25e-4/shared/normsd}{0.033}
\pndef{e13/cifar100-10t/er/adaml25e-4/shared/probe}{72.9}
\pndef{e13/cifar100-10t/er/adaml25e-4/shared/probesd}{1.3}
\pndef{e13/cifar100-10t/er/adaml25e-4/shared/seeds}{63.1, 63.3, 60.4, 62.0, 63.9}
\pndef{e13/cifar100-10t/er/adamw0.05/shared/acc}{76.6}
\pndef{e13/cifar100-10t/er/adamw0.05/shared/accsd}{0.3}
\pndef{e13/cifar100-10t/er/adamw0.05/shared/drop}{3.1}
\pndef{e13/cifar100-10t/er/adamw0.05/shared/dropsd}{0.3}
\pndef{e13/cifar100-10t/er/adamw0.05/shared/jl}{79.3}
\pndef{e13/cifar100-10t/er/adamw0.05/shared/jlsd}{0.3}
\pndef{e13/cifar100-10t/er/adamw0.05/shared/n}{5}
\pndef{e13/cifar100-10t/er/adamw0.05/shared/norm}{1.702}
\pndef{e13/cifar100-10t/er/adamw0.05/shared/normlast}{1.169}
\pndef{e13/cifar100-10t/er/adamw0.05/shared/normlastsd}{0.047}
\pndef{e13/cifar100-10t/er/adamw0.05/shared/normsd}{0.034}
\pndef{e13/cifar100-10t/er/adamw0.05/shared/probe}{80.7}
\pndef{e13/cifar100-10t/er/adamw0.05/shared/probesd}{0.3}
\pndef{e13/cifar100-10t/er/adamw0.05/shared/seeds}{76.8, 76.5, 76.6, 76.8, 76.1}
\pndef{e13/cifar100-10t/er/sgd1e-4/shared/acc}{75.3}
\pndef{e13/cifar100-10t/er/sgd1e-4/shared/accsd}{0.5}
\pndef{e13/cifar100-10t/er/sgd1e-4/shared/drop}{0.9}
\pndef{e13/cifar100-10t/er/sgd1e-4/shared/dropsd}{1.1}
\pndef{e13/cifar100-10t/er/sgd1e-4/shared/jl}{76.1}
\pndef{e13/cifar100-10t/er/sgd1e-4/shared/jlsd}{0.7}
\pndef{e13/cifar100-10t/er/sgd1e-4/shared/n}{5}
\pndef{e13/cifar100-10t/er/sgd1e-4/shared/norm}{1.256}
\pndef{e13/cifar100-10t/er/sgd1e-4/shared/normlast}{1.033}
\pndef{e13/cifar100-10t/er/sgd1e-4/shared/normlastsd}{0.012}
\pndef{e13/cifar100-10t/er/sgd1e-4/shared/normsd}{0.005}
\pndef{e13/cifar100-10t/er/sgd1e-4/shared/probe}{77.3}
\pndef{e13/cifar100-10t/er/sgd1e-4/shared/probesd}{0.3}
\pndef{e13/cifar100-10t/er/sgd1e-4/shared/seeds}{75.9, 75.2, 75.8, 75.2, 74.6}
\pndef{e13/cifar100-10t/ewcl100/adam0/shared/acc}{57.7}
\pndef{e13/cifar100-10t/ewcl100/adam0/shared/accsd}{1.9}
\pndef{e13/cifar100-10t/ewcl100/adam0/shared/drop}{26.1}
\pndef{e13/cifar100-10t/ewcl100/adam0/shared/dropsd}{2.0}
\pndef{e13/cifar100-10t/ewcl100/adam0/shared/jl}{81.2}
\pndef{e13/cifar100-10t/ewcl100/adam0/shared/jlsd}{0.5}
\pndef{e13/cifar100-10t/ewcl100/adam0/shared/n}{5}
\pndef{e13/cifar100-10t/ewcl100/adam0/shared/norm}{1.000}
\pndef{e13/cifar100-10t/ewcl100/adam0/shared/normlast}{1.000}
\pndef{e13/cifar100-10t/ewcl100/adam0/shared/normlastsd}{0.000}
\pndef{e13/cifar100-10t/ewcl100/adam0/shared/normsd}{0.000}
\pndef{e13/cifar100-10t/ewcl100/adam0/shared/probe}{76.5}
\pndef{e13/cifar100-10t/ewcl100/adam0/shared/probesd}{0.5}
\pndef{e13/cifar100-10t/ewcl100/adam0/shared/seeds}{57.5, 58.8, 59.8, 54.7, 57.9}
\pndef{e13/cifar100-10t/ewcl100/adaml21e-4/shared/acc}{51.5}
\pndef{e13/cifar100-10t/ewcl100/adaml21e-4/shared/accsd}{1.3}
\pndef{e13/cifar100-10t/ewcl100/adaml21e-4/shared/drop}{32.3}
\pndef{e13/cifar100-10t/ewcl100/adaml21e-4/shared/dropsd}{1.8}
\pndef{e13/cifar100-10t/ewcl100/adaml21e-4/shared/jl}{80.6}
\pndef{e13/cifar100-10t/ewcl100/adaml21e-4/shared/jlsd}{0.5}
\pndef{e13/cifar100-10t/ewcl100/adaml21e-4/shared/n}{5}
\pndef{e13/cifar100-10t/ewcl100/adaml21e-4/shared/norm}{1.000}
\pndef{e13/cifar100-10t/ewcl100/adaml21e-4/shared/normlast}{1.000}
\pndef{e13/cifar100-10t/ewcl100/adaml21e-4/shared/normlastsd}{0.000}
\pndef{e13/cifar100-10t/ewcl100/adaml21e-4/shared/normsd}{0.000}
\pndef{e13/cifar100-10t/ewcl100/adaml21e-4/shared/probe}{76.7}
\pndef{e13/cifar100-10t/ewcl100/adaml21e-4/shared/probesd}{0.3}
\pndef{e13/cifar100-10t/ewcl100/adaml21e-4/shared/seeds}{52.0, 51.7, 50.8, 53.1, 49.8}
\pndef{e13/cifar100-10t/ewcl100/adaml25e-4/shared/acc}{51.5}
\pndef{e13/cifar100-10t/ewcl100/adaml25e-4/shared/accsd}{0.8}
\pndef{e13/cifar100-10t/ewcl100/adaml25e-4/shared/drop}{31.5}
\pndef{e13/cifar100-10t/ewcl100/adaml25e-4/shared/dropsd}{1.0}
\pndef{e13/cifar100-10t/ewcl100/adaml25e-4/shared/jl}{79.8}
\pndef{e13/cifar100-10t/ewcl100/adaml25e-4/shared/jlsd}{0.3}
\pndef{e13/cifar100-10t/ewcl100/adaml25e-4/shared/n}{5}
\pndef{e13/cifar100-10t/ewcl100/adaml25e-4/shared/norm}{0.998}
\pndef{e13/cifar100-10t/ewcl100/adaml25e-4/shared/normlast}{0.998}
\pndef{e13/cifar100-10t/ewcl100/adaml25e-4/shared/normlastsd}{0.001}
\pndef{e13/cifar100-10t/ewcl100/adaml25e-4/shared/normsd}{0.000}
\pndef{e13/cifar100-10t/ewcl100/adaml25e-4/shared/probe}{76.4}
\pndef{e13/cifar100-10t/ewcl100/adaml25e-4/shared/probesd}{0.4}
\pndef{e13/cifar100-10t/ewcl100/adaml25e-4/shared/seeds}{51.0, 52.2, 51.3, 52.5, 50.6}
\pndef{e13/cifar100-10t/ewcl100/adamw0.05/shared/acc}{58.2}
\pndef{e13/cifar100-10t/ewcl100/adamw0.05/shared/accsd}{1.9}
\pndef{e13/cifar100-10t/ewcl100/adamw0.05/shared/drop}{25.5}
\pndef{e13/cifar100-10t/ewcl100/adamw0.05/shared/dropsd}{2.4}
\pndef{e13/cifar100-10t/ewcl100/adamw0.05/shared/jl}{81.1}
\pndef{e13/cifar100-10t/ewcl100/adamw0.05/shared/jlsd}{0.4}
\pndef{e13/cifar100-10t/ewcl100/adamw0.05/shared/n}{5}
\pndef{e13/cifar100-10t/ewcl100/adamw0.05/shared/norm}{1.000}
\pndef{e13/cifar100-10t/ewcl100/adamw0.05/shared/normlast}{1.000}
\pndef{e13/cifar100-10t/ewcl100/adamw0.05/shared/normlastsd}{0.000}
\pndef{e13/cifar100-10t/ewcl100/adamw0.05/shared/normsd}{0.000}
\pndef{e13/cifar100-10t/ewcl100/adamw0.05/shared/probe}{77.1}
\pndef{e13/cifar100-10t/ewcl100/adamw0.05/shared/probesd}{0.6}
\pndef{e13/cifar100-10t/ewcl100/adamw0.05/shared/seeds}{55.5, 59.5, 60.4, 57.2, 58.1}
\pndef{e13/cifar100-10t/ewcl100/sgd1e-4/shared/acc}{59.6}
\pndef{e13/cifar100-10t/ewcl100/sgd1e-4/shared/accsd}{1.8}
\pndef{e13/cifar100-10t/ewcl100/sgd1e-4/shared/drop}{15.3}
\pndef{e13/cifar100-10t/ewcl100/sgd1e-4/shared/dropsd}{2.2}
\pndef{e13/cifar100-10t/ewcl100/sgd1e-4/shared/jl}{73.4}
\pndef{e13/cifar100-10t/ewcl100/sgd1e-4/shared/jlsd}{0.6}
\pndef{e13/cifar100-10t/ewcl100/sgd1e-4/shared/n}{5}
\pndef{e13/cifar100-10t/ewcl100/sgd1e-4/shared/norm}{1.000}
\pndef{e13/cifar100-10t/ewcl100/sgd1e-4/shared/normlast}{1.000}
\pndef{e13/cifar100-10t/ewcl100/sgd1e-4/shared/normlastsd}{0.000}
\pndef{e13/cifar100-10t/ewcl100/sgd1e-4/shared/normsd}{0.000}
\pndef{e13/cifar100-10t/ewcl100/sgd1e-4/shared/probe}{65.3}
\pndef{e13/cifar100-10t/ewcl100/sgd1e-4/shared/probesd}{0.8}
\pndef{e13/cifar100-10t/ewcl100/sgd1e-4/shared/seeds}{61.6, 61.0, 58.8, 57.0, 59.8}
\pndef{e13/cifar100-10t/lwf/adam0/shared/acc}{77.0}
\pndef{e13/cifar100-10t/lwf/adam0/shared/accsd}{1.3}
\pndef{e13/cifar100-10t/lwf/adam0/shared/drop}{8.1}
\pndef{e13/cifar100-10t/lwf/adam0/shared/dropsd}{1.0}
\pndef{e13/cifar100-10t/lwf/adam0/shared/jl}{84.4}
\pndef{e13/cifar100-10t/lwf/adam0/shared/jlsd}{0.6}
\pndef{e13/cifar100-10t/lwf/adam0/shared/n}{5}
\pndef{e13/cifar100-10t/lwf/adam0/shared/norm}{1.189}
\pndef{e13/cifar100-10t/lwf/adam0/shared/normlast}{1.102}
\pndef{e13/cifar100-10t/lwf/adam0/shared/normlastsd}{0.017}
\pndef{e13/cifar100-10t/lwf/adam0/shared/normsd}{0.015}
\pndef{e13/cifar100-10t/lwf/adam0/shared/probe}{82.6}
\pndef{e13/cifar100-10t/lwf/adam0/shared/probesd}{0.6}
\pndef{e13/cifar100-10t/lwf/adam0/shared/seeds}{76.8, 77.4, 75.1, 78.5, 77.4}
\pndef{e13/cifar100-10t/lwf/adaml21e-4/shared/acc}{68.8}
\pndef{e13/cifar100-10t/lwf/adaml21e-4/shared/accsd}{2.3}
\pndef{e13/cifar100-10t/lwf/adaml21e-4/shared/drop}{17.4}
\pndef{e13/cifar100-10t/lwf/adaml21e-4/shared/dropsd}{2.3}
\pndef{e13/cifar100-10t/lwf/adaml21e-4/shared/jl}{84.4}
\pndef{e13/cifar100-10t/lwf/adaml21e-4/shared/jlsd}{0.3}
\pndef{e13/cifar100-10t/lwf/adaml21e-4/shared/n}{5}
\pndef{e13/cifar100-10t/lwf/adaml21e-4/shared/norm}{1.271}
\pndef{e13/cifar100-10t/lwf/adaml21e-4/shared/normlast}{1.178}
\pndef{e13/cifar100-10t/lwf/adaml21e-4/shared/normlastsd}{0.015}
\pndef{e13/cifar100-10t/lwf/adaml21e-4/shared/normsd}{0.010}
\pndef{e13/cifar100-10t/lwf/adaml21e-4/shared/probe}{80.7}
\pndef{e13/cifar100-10t/lwf/adaml21e-4/shared/probesd}{0.7}
\pndef{e13/cifar100-10t/lwf/adaml21e-4/shared/seeds}{69.5, 69.5, 64.8, 70.9, 69.1}
\pndef{e13/cifar100-10t/lwf/adaml25e-4/shared/acc}{49.7}
\pndef{e13/cifar100-10t/lwf/adaml25e-4/shared/accsd}{7.5}
\pndef{e13/cifar100-10t/lwf/adaml25e-4/shared/drop}{38.5}
\pndef{e13/cifar100-10t/lwf/adaml25e-4/shared/dropsd}{7.8}
\pndef{e13/cifar100-10t/lwf/adaml25e-4/shared/jl}{84.3}
\pndef{e13/cifar100-10t/lwf/adaml25e-4/shared/jlsd}{0.5}
\pndef{e13/cifar100-10t/lwf/adaml25e-4/shared/n}{5}
\pndef{e13/cifar100-10t/lwf/adaml25e-4/shared/norm}{1.133}
\pndef{e13/cifar100-10t/lwf/adaml25e-4/shared/normlast}{1.030}
\pndef{e13/cifar100-10t/lwf/adaml25e-4/shared/normlastsd}{0.088}
\pndef{e13/cifar100-10t/lwf/adaml25e-4/shared/normsd}{0.142}
\pndef{e13/cifar100-10t/lwf/adaml25e-4/shared/probe}{75.7}
\pndef{e13/cifar100-10t/lwf/adaml25e-4/shared/probesd}{2.4}
\pndef{e13/cifar100-10t/lwf/adaml25e-4/shared/seeds}{50.7, 53.1, 37.0, 56.7, 50.8}
\pndef{e13/cifar100-10t/lwf/adamw0.05/shared/acc}{76.7}
\pndef{e13/cifar100-10t/lwf/adamw0.05/shared/accsd}{1.3}
\pndef{e13/cifar100-10t/lwf/adamw0.05/shared/drop}{8.4}
\pndef{e13/cifar100-10t/lwf/adamw0.05/shared/dropsd}{1.3}
\pndef{e13/cifar100-10t/lwf/adamw0.05/shared/jl}{84.2}
\pndef{e13/cifar100-10t/lwf/adamw0.05/shared/jlsd}{0.4}
\pndef{e13/cifar100-10t/lwf/adamw0.05/shared/n}{5}
\pndef{e13/cifar100-10t/lwf/adamw0.05/shared/norm}{1.180}
\pndef{e13/cifar100-10t/lwf/adamw0.05/shared/normlast}{1.102}
\pndef{e13/cifar100-10t/lwf/adamw0.05/shared/normlastsd}{0.019}
\pndef{e13/cifar100-10t/lwf/adamw0.05/shared/normsd}{0.015}
\pndef{e13/cifar100-10t/lwf/adamw0.05/shared/probe}{82.6}
\pndef{e13/cifar100-10t/lwf/adamw0.05/shared/probesd}{0.6}
\pndef{e13/cifar100-10t/lwf/adamw0.05/shared/seeds}{75.9, 76.5, 75.0, 78.3, 77.7}
\pndef{e13/cifar100-10t/lwf/sgd1e-4/shared/acc}{75.0}
\pndef{e13/cifar100-10t/lwf/sgd1e-4/shared/accsd}{1.0}
\pndef{e13/cifar100-10t/lwf/sgd1e-4/shared/drop}{5.1}
\pndef{e13/cifar100-10t/lwf/sgd1e-4/shared/dropsd}{0.7}
\pndef{e13/cifar100-10t/lwf/sgd1e-4/shared/jl}{79.6}
\pndef{e13/cifar100-10t/lwf/sgd1e-4/shared/jlsd}{0.7}
\pndef{e13/cifar100-10t/lwf/sgd1e-4/shared/n}{5}
\pndef{e13/cifar100-10t/lwf/sgd1e-4/shared/norm}{0.872}
\pndef{e13/cifar100-10t/lwf/sgd1e-4/shared/normlast}{0.949}
\pndef{e13/cifar100-10t/lwf/sgd1e-4/shared/normlastsd}{0.004}
\pndef{e13/cifar100-10t/lwf/sgd1e-4/shared/normsd}{0.003}
\pndef{e13/cifar100-10t/lwf/sgd1e-4/shared/probe}{78.1}
\pndef{e13/cifar100-10t/lwf/sgd1e-4/shared/probesd}{1.2}
\pndef{e13/cifar100-10t/lwf/sgd1e-4/shared/seeds}{74.1, 75.0, 76.6, 75.0, 74.2}
\pndef{e13/cifar100-10t/uniform/adam0/shared/acc}{34.4}
\pndef{e13/cifar100-10t/uniform/adam0/shared/accsd}{3.6}
\pndef{e13/cifar100-10t/uniform/adam0/shared/drop}{56.0}
\pndef{e13/cifar100-10t/uniform/adam0/shared/dropsd}{4.2}
\pndef{e13/cifar100-10t/uniform/adam0/shared/jl}{84.9}
\pndef{e13/cifar100-10t/uniform/adam0/shared/jlsd}{0.4}
\pndef{e13/cifar100-10t/uniform/adam0/shared/n}{5}
\pndef{e13/cifar100-10t/uniform/adam0/shared/norm}{1.000}
\pndef{e13/cifar100-10t/uniform/adam0/shared/normlast}{1.000}
\pndef{e13/cifar100-10t/uniform/adam0/shared/normlastsd}{0.000}
\pndef{e13/cifar100-10t/uniform/adam0/shared/normsd}{0.000}
\pndef{e13/cifar100-10t/uniform/adam0/shared/probe}{74.7}
\pndef{e13/cifar100-10t/uniform/adam0/shared/probesd}{1.4}
\pndef{e13/cifar100-10t/uniform/adam0/shared/seeds}{31.9, 39.7, 35.7, 30.3, 34.6}
\pndef{e13/cifar100-10t/uniform/adaml21e-4/shared/acc}{26.2}
\pndef{e13/cifar100-10t/uniform/adaml21e-4/shared/accsd}{1.5}
\pndef{e13/cifar100-10t/uniform/adaml21e-4/shared/drop}{64.3}
\pndef{e13/cifar100-10t/uniform/adaml21e-4/shared/dropsd}{2.2}
\pndef{e13/cifar100-10t/uniform/adaml21e-4/shared/jl}{84.0}
\pndef{e13/cifar100-10t/uniform/adaml21e-4/shared/jlsd}{0.8}
\pndef{e13/cifar100-10t/uniform/adaml21e-4/shared/n}{5}
\pndef{e13/cifar100-10t/uniform/adaml21e-4/shared/norm}{0.000}
\pndef{e13/cifar100-10t/uniform/adaml21e-4/shared/normlast}{0.000}
\pndef{e13/cifar100-10t/uniform/adaml21e-4/shared/normlastsd}{0.000}
\pndef{e13/cifar100-10t/uniform/adaml21e-4/shared/normsd}{0.000}
\pndef{e13/cifar100-10t/uniform/adaml21e-4/shared/probe}{65.7}
\pndef{e13/cifar100-10t/uniform/adaml21e-4/shared/probesd}{2.3}
\pndef{e13/cifar100-10t/uniform/adaml21e-4/shared/seeds}{26.3, 24.8, 25.9, 25.3, 28.8}
\pndef{e13/cifar100-10t/uniform/adaml25e-4/shared/acc}{26.7}
\pndef{e13/cifar100-10t/uniform/adaml25e-4/shared/accsd}{1.6}
\pndef{e13/cifar100-10t/uniform/adaml25e-4/shared/drop}{61.2}
\pndef{e13/cifar100-10t/uniform/adaml25e-4/shared/dropsd}{2.1}
\pndef{e13/cifar100-10t/uniform/adaml25e-4/shared/jl}{81.8}
\pndef{e13/cifar100-10t/uniform/adaml25e-4/shared/jlsd}{1.2}
\pndef{e13/cifar100-10t/uniform/adaml25e-4/shared/n}{5}
\pndef{e13/cifar100-10t/uniform/adaml25e-4/shared/norm}{0.000}
\pndef{e13/cifar100-10t/uniform/adaml25e-4/shared/normlast}{0.001}
\pndef{e13/cifar100-10t/uniform/adaml25e-4/shared/normlastsd}{0.000}
\pndef{e13/cifar100-10t/uniform/adaml25e-4/shared/normsd}{0.000}
\pndef{e13/cifar100-10t/uniform/adaml25e-4/shared/probe}{58.0}
\pndef{e13/cifar100-10t/uniform/adaml25e-4/shared/probesd}{1.5}
\pndef{e13/cifar100-10t/uniform/adaml25e-4/shared/seeds}{27.6, 24.5, 27.4, 28.4, 25.6}
\pndef{e13/cifar100-10t/uniform/adamw0.05/shared/acc}{32.4}
\pndef{e13/cifar100-10t/uniform/adamw0.05/shared/accsd}{3.7}
\pndef{e13/cifar100-10t/uniform/adamw0.05/shared/drop}{58.2}
\pndef{e13/cifar100-10t/uniform/adamw0.05/shared/dropsd}{5.2}
\pndef{e13/cifar100-10t/uniform/adamw0.05/shared/jl}{84.7}
\pndef{e13/cifar100-10t/uniform/adamw0.05/shared/jlsd}{1.0}
\pndef{e13/cifar100-10t/uniform/adamw0.05/shared/n}{5}
\pndef{e13/cifar100-10t/uniform/adamw0.05/shared/norm}{0.977}
\pndef{e13/cifar100-10t/uniform/adamw0.05/shared/normlast}{0.995}
\pndef{e13/cifar100-10t/uniform/adamw0.05/shared/normlastsd}{0.000}
\pndef{e13/cifar100-10t/uniform/adamw0.05/shared/normsd}{0.000}
\pndef{e13/cifar100-10t/uniform/adamw0.05/shared/probe}{74.4}
\pndef{e13/cifar100-10t/uniform/adamw0.05/shared/probesd}{0.7}
\pndef{e13/cifar100-10t/uniform/adamw0.05/shared/seeds}{29.0, 35.0, 37.0, 28.3, 32.7}
\pndef{e13/cifar100-10t/uniform/sgd1e-4/shared/acc}{45.3}
\pndef{e13/cifar100-10t/uniform/sgd1e-4/shared/accsd}{4.3}
\pndef{e13/cifar100-10t/uniform/sgd1e-4/shared/drop}{40.5}
\pndef{e13/cifar100-10t/uniform/sgd1e-4/shared/dropsd}{4.8}
\pndef{e13/cifar100-10t/uniform/sgd1e-4/shared/jl}{81.8}
\pndef{e13/cifar100-10t/uniform/sgd1e-4/shared/jlsd}{0.4}
\pndef{e13/cifar100-10t/uniform/sgd1e-4/shared/n}{5}
\pndef{e13/cifar100-10t/uniform/sgd1e-4/shared/norm}{0.979}
\pndef{e13/cifar100-10t/uniform/sgd1e-4/shared/normlast}{0.996}
\pndef{e13/cifar100-10t/uniform/sgd1e-4/shared/normlastsd}{0.000}
\pndef{e13/cifar100-10t/uniform/sgd1e-4/shared/normsd}{0.000}
\pndef{e13/cifar100-10t/uniform/sgd1e-4/shared/probe}{73.6}
\pndef{e13/cifar100-10t/uniform/sgd1e-4/shared/probesd}{0.8}
\pndef{e13/cifar100-10t/uniform/sgd1e-4/shared/seeds}{46.6, 44.9, 49.4, 38.1, 47.6}
\pndef{e13/cifar100-20t-alr0.0001/er/adaml21e-4/shared/acc}{70.1}
\pndef{e13/cifar100-20t-alr0.0001/er/adaml21e-4/shared/accsd}{0.5}
\pndef{e13/cifar100-20t-alr0.0001/er/adaml21e-4/shared/drop}{2.4}
\pndef{e13/cifar100-20t-alr0.0001/er/adaml21e-4/shared/dropsd}{0.5}
\pndef{e13/cifar100-20t-alr0.0001/er/adaml21e-4/shared/jl}{72.4}
\pndef{e13/cifar100-20t-alr0.0001/er/adaml21e-4/shared/jlsd}{0.5}
\pndef{e13/cifar100-20t-alr0.0001/er/adaml21e-4/shared/n}{5}
\pndef{e13/cifar100-20t-alr0.0001/er/adaml21e-4/shared/norm}{2.370}
\pndef{e13/cifar100-20t-alr0.0001/er/adaml21e-4/shared/normlast}{1.223}
\pndef{e13/cifar100-20t-alr0.0001/er/adaml21e-4/shared/normlastsd}{0.037}
\pndef{e13/cifar100-20t-alr0.0001/er/adaml21e-4/shared/normsd}{0.015}
\pndef{e13/cifar100-20t-alr0.0001/er/adaml21e-4/shared/probe}{76.5}
\pndef{e13/cifar100-20t-alr0.0001/er/adaml21e-4/shared/probesd}{0.5}
\pndef{e13/cifar100-20t-alr0.0001/er/adaml21e-4/shared/seeds}{69.9, 70.3, 69.9, 70.9, 69.6}
\pndef{e13/cifar100-20t-alr0.0001/er/adamw0.05/shared/acc}{74.9}
\pndef{e13/cifar100-20t-alr0.0001/er/adamw0.05/shared/accsd}{0.2}
\pndef{e13/cifar100-20t-alr0.0001/er/adamw0.05/shared/drop}{2.9}
\pndef{e13/cifar100-20t-alr0.0001/er/adamw0.05/shared/dropsd}{0.6}
\pndef{e13/cifar100-20t-alr0.0001/er/adamw0.05/shared/jl}{77.6}
\pndef{e13/cifar100-20t-alr0.0001/er/adamw0.05/shared/jlsd}{0.5}
\pndef{e13/cifar100-20t-alr0.0001/er/adamw0.05/shared/n}{5}
\pndef{e13/cifar100-20t-alr0.0001/er/adamw0.05/shared/norm}{1.526}
\pndef{e13/cifar100-20t-alr0.0001/er/adamw0.05/shared/normlast}{1.059}
\pndef{e13/cifar100-20t-alr0.0001/er/adamw0.05/shared/normlastsd}{0.012}
\pndef{e13/cifar100-20t-alr0.0001/er/adamw0.05/shared/normsd}{0.007}
\pndef{e13/cifar100-20t-alr0.0001/er/adamw0.05/shared/probe}{79.1}
\pndef{e13/cifar100-20t-alr0.0001/er/adamw0.05/shared/probesd}{0.3}
\pndef{e13/cifar100-20t-alr0.0001/er/adamw0.05/shared/seeds}{75.0, 74.6, 75.0, 74.7, 75.1}
\pndef{e13/cifar100-20t-alr0.0001/lwf/adaml21e-4/shared/acc}{35.5}
\pndef{e13/cifar100-20t-alr0.0001/lwf/adaml21e-4/shared/accsd}{1.5}
\pndef{e13/cifar100-20t-alr0.0001/lwf/adaml21e-4/shared/drop}{47.8}
\pndef{e13/cifar100-20t-alr0.0001/lwf/adaml21e-4/shared/dropsd}{1.6}
\pndef{e13/cifar100-20t-alr0.0001/lwf/adaml21e-4/shared/jl}{80.9}
\pndef{e13/cifar100-20t-alr0.0001/lwf/adaml21e-4/shared/jlsd}{0.4}
\pndef{e13/cifar100-20t-alr0.0001/lwf/adaml21e-4/shared/n}{5}
\pndef{e13/cifar100-20t-alr0.0001/lwf/adaml21e-4/shared/norm}{1.032}
\pndef{e13/cifar100-20t-alr0.0001/lwf/adaml21e-4/shared/normlast}{0.826}
\pndef{e13/cifar100-20t-alr0.0001/lwf/adaml21e-4/shared/normlastsd}{0.052}
\pndef{e13/cifar100-20t-alr0.0001/lwf/adaml21e-4/shared/normsd}{0.010}
\pndef{e13/cifar100-20t-alr0.0001/lwf/adaml21e-4/shared/probe}{77.2}
\pndef{e13/cifar100-20t-alr0.0001/lwf/adaml21e-4/shared/probesd}{0.6}
\pndef{e13/cifar100-20t-alr0.0001/lwf/adaml21e-4/shared/seeds}{34.0, 36.7, 37.4, 35.2, 34.2}
\pndef{e13/cifar100-20t-alr0.0001/lwf/adamw0.05/shared/acc}{55.6}
\pndef{e13/cifar100-20t-alr0.0001/lwf/adamw0.05/shared/accsd}{0.5}
\pndef{e13/cifar100-20t-alr0.0001/lwf/adamw0.05/shared/drop}{27.5}
\pndef{e13/cifar100-20t-alr0.0001/lwf/adamw0.05/shared/dropsd}{0.6}
\pndef{e13/cifar100-20t-alr0.0001/lwf/adamw0.05/shared/jl}{81.8}
\pndef{e13/cifar100-20t-alr0.0001/lwf/adamw0.05/shared/jlsd}{0.4}
\pndef{e13/cifar100-20t-alr0.0001/lwf/adamw0.05/shared/n}{5}
\pndef{e13/cifar100-20t-alr0.0001/lwf/adamw0.05/shared/norm}{1.097}
\pndef{e13/cifar100-20t-alr0.0001/lwf/adamw0.05/shared/normlast}{1.051}
\pndef{e13/cifar100-20t-alr0.0001/lwf/adamw0.05/shared/normlastsd}{0.012}
\pndef{e13/cifar100-20t-alr0.0001/lwf/adamw0.05/shared/normsd}{0.005}
\pndef{e13/cifar100-20t-alr0.0001/lwf/adamw0.05/shared/probe}{78.5}
\pndef{e13/cifar100-20t-alr0.0001/lwf/adamw0.05/shared/probesd}{0.4}
\pndef{e13/cifar100-20t-alr0.0001/lwf/adamw0.05/shared/seeds}{56.3, 56.2, 55.0, 55.4, 55.4}
\pndef{e13/cifar100-20t-alr0.0001/uniform/adaml21e-4/shared/acc}{25.1}
\pndef{e13/cifar100-20t-alr0.0001/uniform/adaml21e-4/shared/accsd}{0.9}
\pndef{e13/cifar100-20t-alr0.0001/uniform/adaml21e-4/shared/drop}{58.3}
\pndef{e13/cifar100-20t-alr0.0001/uniform/adaml21e-4/shared/dropsd}{1.1}
\pndef{e13/cifar100-20t-alr0.0001/uniform/adaml21e-4/shared/jl}{80.4}
\pndef{e13/cifar100-20t-alr0.0001/uniform/adaml21e-4/shared/jlsd}{0.3}
\pndef{e13/cifar100-20t-alr0.0001/uniform/adaml21e-4/shared/n}{5}
\pndef{e13/cifar100-20t-alr0.0001/uniform/adaml21e-4/shared/norm}{0.003}
\pndef{e13/cifar100-20t-alr0.0001/uniform/adaml21e-4/shared/normlast}{0.050}
\pndef{e13/cifar100-20t-alr0.0001/uniform/adaml21e-4/shared/normlastsd}{0.008}
\pndef{e13/cifar100-20t-alr0.0001/uniform/adaml21e-4/shared/normsd}{0.000}
\pndef{e13/cifar100-20t-alr0.0001/uniform/adaml21e-4/shared/probe}{75.5}
\pndef{e13/cifar100-20t-alr0.0001/uniform/adaml21e-4/shared/probesd}{0.3}
\pndef{e13/cifar100-20t-alr0.0001/uniform/adaml21e-4/shared/seeds}{24.1, 24.8, 26.1, 26.0, 24.3}
\pndef{e13/cifar100-20t-alr0.0001/uniform/adamw0.05/shared/acc}{29.5}
\pndef{e13/cifar100-20t-alr0.0001/uniform/adamw0.05/shared/accsd}{0.7}
\pndef{e13/cifar100-20t-alr0.0001/uniform/adamw0.05/shared/drop}{54.9}
\pndef{e13/cifar100-20t-alr0.0001/uniform/adamw0.05/shared/dropsd}{0.7}
\pndef{e13/cifar100-20t-alr0.0001/uniform/adamw0.05/shared/jl}{81.7}
\pndef{e13/cifar100-20t-alr0.0001/uniform/adamw0.05/shared/jlsd}{0.2}
\pndef{e13/cifar100-20t-alr0.0001/uniform/adamw0.05/shared/n}{5}
\pndef{e13/cifar100-20t-alr0.0001/uniform/adamw0.05/shared/norm}{0.995}
\pndef{e13/cifar100-20t-alr0.0001/uniform/adamw0.05/shared/normlast}{1.000}
\pndef{e13/cifar100-20t-alr0.0001/uniform/adamw0.05/shared/normlastsd}{0.000}
\pndef{e13/cifar100-20t-alr0.0001/uniform/adamw0.05/shared/normsd}{0.000}
\pndef{e13/cifar100-20t-alr0.0001/uniform/adamw0.05/shared/probe}{75.5}
\pndef{e13/cifar100-20t-alr0.0001/uniform/adamw0.05/shared/probesd}{0.6}
\pndef{e13/cifar100-20t-alr0.0001/uniform/adamw0.05/shared/seeds}{28.8, 29.0, 29.3, 30.6, 29.9}
\pndef{e13/cifar100-20t-alr0.0003/er/adaml21e-4/shared/acc}{74.7}
\pndef{e13/cifar100-20t-alr0.0003/er/adaml21e-4/shared/accsd}{0.9}
\pndef{e13/cifar100-20t-alr0.0003/er/adaml21e-4/shared/drop}{5.7}
\pndef{e13/cifar100-20t-alr0.0003/er/adaml21e-4/shared/dropsd}{0.6}
\pndef{e13/cifar100-20t-alr0.0003/er/adaml21e-4/shared/jl}{80.0}
\pndef{e13/cifar100-20t-alr0.0003/er/adaml21e-4/shared/jlsd}{0.7}
\pndef{e13/cifar100-20t-alr0.0003/er/adaml21e-4/shared/n}{5}
\pndef{e13/cifar100-20t-alr0.0003/er/adaml21e-4/shared/norm}{2.373}
\pndef{e13/cifar100-20t-alr0.0003/er/adaml21e-4/shared/normlast}{1.219}
\pndef{e13/cifar100-20t-alr0.0003/er/adaml21e-4/shared/normlastsd}{0.032}
\pndef{e13/cifar100-20t-alr0.0003/er/adaml21e-4/shared/normsd}{0.027}
\pndef{e13/cifar100-20t-alr0.0003/er/adaml21e-4/shared/probe}{81.0}
\pndef{e13/cifar100-20t-alr0.0003/er/adaml21e-4/shared/probesd}{0.7}
\pndef{e13/cifar100-20t-alr0.0003/er/adaml21e-4/shared/seeds}{74.4, 75.1, 75.8, 73.4, 74.6}
\pndef{e13/cifar100-20t-alr0.0003/er/adamw0.05/shared/acc}{78.4}
\pndef{e13/cifar100-20t-alr0.0003/er/adamw0.05/shared/accsd}{0.6}
\pndef{e13/cifar100-20t-alr0.0003/er/adamw0.05/shared/drop}{5.1}
\pndef{e13/cifar100-20t-alr0.0003/er/adamw0.05/shared/dropsd}{0.4}
\pndef{e13/cifar100-20t-alr0.0003/er/adamw0.05/shared/jl}{83.2}
\pndef{e13/cifar100-20t-alr0.0003/er/adamw0.05/shared/jlsd}{0.4}
\pndef{e13/cifar100-20t-alr0.0003/er/adamw0.05/shared/n}{5}
\pndef{e13/cifar100-20t-alr0.0003/er/adamw0.05/shared/norm}{1.946}
\pndef{e13/cifar100-20t-alr0.0003/er/adamw0.05/shared/normlast}{1.128}
\pndef{e13/cifar100-20t-alr0.0003/er/adamw0.05/shared/normlastsd}{0.020}
\pndef{e13/cifar100-20t-alr0.0003/er/adamw0.05/shared/normsd}{0.011}
\pndef{e13/cifar100-20t-alr0.0003/er/adamw0.05/shared/probe}{83.3}
\pndef{e13/cifar100-20t-alr0.0003/er/adamw0.05/shared/probesd}{0.3}
\pndef{e13/cifar100-20t-alr0.0003/er/adamw0.05/shared/seeds}{78.5, 78.7, 79.1, 77.7, 77.9}
\pndef{e13/cifar100-20t-alr0.0003/lwf/adaml21e-4/shared/acc}{50.9}
\pndef{e13/cifar100-20t-alr0.0003/lwf/adaml21e-4/shared/accsd}{2.5}
\pndef{e13/cifar100-20t-alr0.0003/lwf/adaml21e-4/shared/drop}{37.4}
\pndef{e13/cifar100-20t-alr0.0003/lwf/adaml21e-4/shared/dropsd}{2.3}
\pndef{e13/cifar100-20t-alr0.0003/lwf/adaml21e-4/shared/jl}{86.5}
\pndef{e13/cifar100-20t-alr0.0003/lwf/adaml21e-4/shared/jlsd}{0.5}
\pndef{e13/cifar100-20t-alr0.0003/lwf/adaml21e-4/shared/n}{5}
\pndef{e13/cifar100-20t-alr0.0003/lwf/adaml21e-4/shared/norm}{1.200}
\pndef{e13/cifar100-20t-alr0.0003/lwf/adaml21e-4/shared/normlast}{1.000}
\pndef{e13/cifar100-20t-alr0.0003/lwf/adaml21e-4/shared/normlastsd}{0.045}
\pndef{e13/cifar100-20t-alr0.0003/lwf/adaml21e-4/shared/normsd}{0.024}
\pndef{e13/cifar100-20t-alr0.0003/lwf/adaml21e-4/shared/probe}{80.6}
\pndef{e13/cifar100-20t-alr0.0003/lwf/adaml21e-4/shared/probesd}{0.6}
\pndef{e13/cifar100-20t-alr0.0003/lwf/adaml21e-4/shared/seeds}{49.8, 54.6, 52.2, 48.1, 50.0}
\pndef{e13/cifar100-20t-alr0.0003/lwf/adamw0.05/shared/acc}{68.7}
\pndef{e13/cifar100-20t-alr0.0003/lwf/adamw0.05/shared/accsd}{0.6}
\pndef{e13/cifar100-20t-alr0.0003/lwf/adamw0.05/shared/drop}{18.7}
\pndef{e13/cifar100-20t-alr0.0003/lwf/adamw0.05/shared/dropsd}{0.9}
\pndef{e13/cifar100-20t-alr0.0003/lwf/adamw0.05/shared/jl}{86.5}
\pndef{e13/cifar100-20t-alr0.0003/lwf/adamw0.05/shared/jlsd}{0.3}
\pndef{e13/cifar100-20t-alr0.0003/lwf/adamw0.05/shared/n}{5}
\pndef{e13/cifar100-20t-alr0.0003/lwf/adamw0.05/shared/norm}{1.209}
\pndef{e13/cifar100-20t-alr0.0003/lwf/adamw0.05/shared/normlast}{1.144}
\pndef{e13/cifar100-20t-alr0.0003/lwf/adamw0.05/shared/normlastsd}{0.013}
\pndef{e13/cifar100-20t-alr0.0003/lwf/adamw0.05/shared/normsd}{0.008}
\pndef{e13/cifar100-20t-alr0.0003/lwf/adamw0.05/shared/probe}{83.7}
\pndef{e13/cifar100-20t-alr0.0003/lwf/adamw0.05/shared/probesd}{0.4}
\pndef{e13/cifar100-20t-alr0.0003/lwf/adamw0.05/shared/seeds}{69.2, 68.1, 68.7, 68.3, 69.5}
\pndef{e13/cifar100-20t-alr0.0003/uniform/adaml21e-4/shared/acc}{23.9}
\pndef{e13/cifar100-20t-alr0.0003/uniform/adaml21e-4/shared/accsd}{0.8}
\pndef{e13/cifar100-20t-alr0.0003/uniform/adaml21e-4/shared/drop}{64.8}
\pndef{e13/cifar100-20t-alr0.0003/uniform/adaml21e-4/shared/dropsd}{0.9}
\pndef{e13/cifar100-20t-alr0.0003/uniform/adaml21e-4/shared/jl}{85.4}
\pndef{e13/cifar100-20t-alr0.0003/uniform/adaml21e-4/shared/jlsd}{0.5}
\pndef{e13/cifar100-20t-alr0.0003/uniform/adaml21e-4/shared/n}{5}
\pndef{e13/cifar100-20t-alr0.0003/uniform/adaml21e-4/shared/norm}{0.000}
\pndef{e13/cifar100-20t-alr0.0003/uniform/adaml21e-4/shared/normlast}{0.003}
\pndef{e13/cifar100-20t-alr0.0003/uniform/adaml21e-4/shared/normlastsd}{0.001}
\pndef{e13/cifar100-20t-alr0.0003/uniform/adaml21e-4/shared/normsd}{0.000}
\pndef{e13/cifar100-20t-alr0.0003/uniform/adaml21e-4/shared/probe}{69.0}
\pndef{e13/cifar100-20t-alr0.0003/uniform/adaml21e-4/shared/probesd}{1.0}
\pndef{e13/cifar100-20t-alr0.0003/uniform/adaml21e-4/shared/seeds}{23.6, 24.7, 24.0, 22.7, 24.3}
\pndef{e13/cifar100-20t-alr0.0003/uniform/adamw0.05/shared/acc}{27.3}
\pndef{e13/cifar100-20t-alr0.0003/uniform/adamw0.05/shared/accsd}{1.3}
\pndef{e13/cifar100-20t-alr0.0003/uniform/adamw0.05/shared/drop}{61.7}
\pndef{e13/cifar100-20t-alr0.0003/uniform/adamw0.05/shared/dropsd}{1.2}
\pndef{e13/cifar100-20t-alr0.0003/uniform/adamw0.05/shared/jl}{85.9}
\pndef{e13/cifar100-20t-alr0.0003/uniform/adamw0.05/shared/jlsd}{0.3}
\pndef{e13/cifar100-20t-alr0.0003/uniform/adamw0.05/shared/n}{5}
\pndef{e13/cifar100-20t-alr0.0003/uniform/adamw0.05/shared/norm}{0.986}
\pndef{e13/cifar100-20t-alr0.0003/uniform/adamw0.05/shared/normlast}{0.999}
\pndef{e13/cifar100-20t-alr0.0003/uniform/adamw0.05/shared/normlastsd}{0.000}
\pndef{e13/cifar100-20t-alr0.0003/uniform/adamw0.05/shared/normsd}{0.000}
\pndef{e13/cifar100-20t-alr0.0003/uniform/adamw0.05/shared/probe}{77.0}
\pndef{e13/cifar100-20t-alr0.0003/uniform/adamw0.05/shared/probesd}{0.6}
\pndef{e13/cifar100-20t-alr0.0003/uniform/adamw0.05/shared/seeds}{27.9, 28.9, 25.5, 27.2, 26.9}
\pndef{e13/cifar100-20t-alr0.003/er/adaml21e-4/shared/acc}{70.7}
\pndef{e13/cifar100-20t-alr0.003/er/adaml21e-4/shared/accsd}{0.9}
\pndef{e13/cifar100-20t-alr0.003/er/adaml21e-4/shared/drop}{6.0}
\pndef{e13/cifar100-20t-alr0.003/er/adaml21e-4/shared/dropsd}{0.5}
\pndef{e13/cifar100-20t-alr0.003/er/adaml21e-4/shared/jl}{76.4}
\pndef{e13/cifar100-20t-alr0.003/er/adaml21e-4/shared/jlsd}{1.0}
\pndef{e13/cifar100-20t-alr0.003/er/adaml21e-4/shared/n}{5}
\pndef{e13/cifar100-20t-alr0.003/er/adaml21e-4/shared/norm}{2.188}
\pndef{e13/cifar100-20t-alr0.003/er/adaml21e-4/shared/normlast}{1.095}
\pndef{e13/cifar100-20t-alr0.003/er/adaml21e-4/shared/normlastsd}{0.065}
\pndef{e13/cifar100-20t-alr0.003/er/adaml21e-4/shared/normsd}{0.144}
\pndef{e13/cifar100-20t-alr0.003/er/adaml21e-4/shared/probe}{78.3}
\pndef{e13/cifar100-20t-alr0.003/er/adaml21e-4/shared/probesd}{0.7}
\pndef{e13/cifar100-20t-alr0.003/er/adaml21e-4/shared/seeds}{70.4, 69.3, 70.9, 71.9, 70.9}
\pndef{e13/cifar100-20t-alr0.003/er/adamw0.05/shared/acc}{73.4}
\pndef{e13/cifar100-20t-alr0.003/er/adamw0.05/shared/accsd}{1.4}
\pndef{e13/cifar100-20t-alr0.003/er/adamw0.05/shared/drop}{4.2}
\pndef{e13/cifar100-20t-alr0.003/er/adamw0.05/shared/dropsd}{0.8}
\pndef{e13/cifar100-20t-alr0.003/er/adamw0.05/shared/jl}{77.4}
\pndef{e13/cifar100-20t-alr0.003/er/adamw0.05/shared/jlsd}{1.1}
\pndef{e13/cifar100-20t-alr0.003/er/adamw0.05/shared/n}{5}
\pndef{e13/cifar100-20t-alr0.003/er/adamw0.05/shared/norm}{3.287}
\pndef{e13/cifar100-20t-alr0.003/er/adamw0.05/shared/normlast}{1.251}
\pndef{e13/cifar100-20t-alr0.003/er/adamw0.05/shared/normlastsd}{0.023}
\pndef{e13/cifar100-20t-alr0.003/er/adamw0.05/shared/normsd}{0.069}
\pndef{e13/cifar100-20t-alr0.003/er/adamw0.05/shared/probe}{79.9}
\pndef{e13/cifar100-20t-alr0.003/er/adamw0.05/shared/probesd}{1.1}
\pndef{e13/cifar100-20t-alr0.003/er/adamw0.05/shared/seeds}{74.4, 72.0, 75.3, 73.2, 72.2}
\pndef{e13/cifar100-20t-alr0.003/lwf/adaml21e-4/shared/acc}{56.7}
\pndef{e13/cifar100-20t-alr0.003/lwf/adaml21e-4/shared/accsd}{4.1}
\pndef{e13/cifar100-20t-alr0.003/lwf/adaml21e-4/shared/drop}{30.3}
\pndef{e13/cifar100-20t-alr0.003/lwf/adaml21e-4/shared/dropsd}{4.0}
\pndef{e13/cifar100-20t-alr0.003/lwf/adaml21e-4/shared/jl}{85.4}
\pndef{e13/cifar100-20t-alr0.003/lwf/adaml21e-4/shared/jlsd}{0.5}
\pndef{e13/cifar100-20t-alr0.003/lwf/adaml21e-4/shared/n}{5}
\pndef{e13/cifar100-20t-alr0.003/lwf/adaml21e-4/shared/norm}{0.994}
\pndef{e13/cifar100-20t-alr0.003/lwf/adaml21e-4/shared/normlast}{1.154}
\pndef{e13/cifar100-20t-alr0.003/lwf/adaml21e-4/shared/normlastsd}{0.056}
\pndef{e13/cifar100-20t-alr0.003/lwf/adaml21e-4/shared/normsd}{0.097}
\pndef{e13/cifar100-20t-alr0.003/lwf/adaml21e-4/shared/probe}{81.2}
\pndef{e13/cifar100-20t-alr0.003/lwf/adaml21e-4/shared/probesd}{1.5}
\pndef{e13/cifar100-20t-alr0.003/lwf/adaml21e-4/shared/seeds}{60.7, 52.2, 61.3, 55.7, 53.4}
\pndef{e13/cifar100-20t-alr0.003/lwf/adamw0.05/shared/acc}{68.6}
\pndef{e13/cifar100-20t-alr0.003/lwf/adamw0.05/shared/accsd}{1.5}
\pndef{e13/cifar100-20t-alr0.003/lwf/adamw0.05/shared/drop}{17.3}
\pndef{e13/cifar100-20t-alr0.003/lwf/adamw0.05/shared/dropsd}{1.4}
\pndef{e13/cifar100-20t-alr0.003/lwf/adamw0.05/shared/jl}{85.1}
\pndef{e13/cifar100-20t-alr0.003/lwf/adamw0.05/shared/jlsd}{0.5}
\pndef{e13/cifar100-20t-alr0.003/lwf/adamw0.05/shared/n}{5}
\pndef{e13/cifar100-20t-alr0.003/lwf/adamw0.05/shared/norm}{1.161}
\pndef{e13/cifar100-20t-alr0.003/lwf/adamw0.05/shared/normlast}{1.153}
\pndef{e13/cifar100-20t-alr0.003/lwf/adamw0.05/shared/normlastsd}{0.011}
\pndef{e13/cifar100-20t-alr0.003/lwf/adamw0.05/shared/normsd}{0.023}
\pndef{e13/cifar100-20t-alr0.003/lwf/adamw0.05/shared/probe}{83.6}
\pndef{e13/cifar100-20t-alr0.003/lwf/adamw0.05/shared/probesd}{0.9}
\pndef{e13/cifar100-20t-alr0.003/lwf/adamw0.05/shared/seeds}{69.8, 67.6, 70.2, 68.8, 66.5}
\pndef{e13/cifar100-20t-alr0.003/uniform/adaml21e-4/shared/acc}{23.1}
\pndef{e13/cifar100-20t-alr0.003/uniform/adaml21e-4/shared/accsd}{1.2}
\pndef{e13/cifar100-20t-alr0.003/uniform/adaml21e-4/shared/drop}{62.0}
\pndef{e13/cifar100-20t-alr0.003/uniform/adaml21e-4/shared/dropsd}{1.7}
\pndef{e13/cifar100-20t-alr0.003/uniform/adaml21e-4/shared/jl}{82.0}
\pndef{e13/cifar100-20t-alr0.003/uniform/adaml21e-4/shared/jlsd}{1.1}
\pndef{e13/cifar100-20t-alr0.003/uniform/adaml21e-4/shared/n}{5}
\pndef{e13/cifar100-20t-alr0.003/uniform/adaml21e-4/shared/norm}{0.000}
\pndef{e13/cifar100-20t-alr0.003/uniform/adaml21e-4/shared/normlast}{0.000}
\pndef{e13/cifar100-20t-alr0.003/uniform/adaml21e-4/shared/normlastsd}{0.000}
\pndef{e13/cifar100-20t-alr0.003/uniform/adaml21e-4/shared/normsd}{0.000}
\pndef{e13/cifar100-20t-alr0.003/uniform/adaml21e-4/shared/probe}{69.1}
\pndef{e13/cifar100-20t-alr0.003/uniform/adaml21e-4/shared/probesd}{1.3}
\pndef{e13/cifar100-20t-alr0.003/uniform/adaml21e-4/shared/seeds}{23.3, 24.5, 22.7, 23.6, 21.4}
\pndef{e13/cifar100-20t-alr0.003/uniform/adamw0.05/shared/acc}{32.4}
\pndef{e13/cifar100-20t-alr0.003/uniform/adamw0.05/shared/accsd}{3.0}
\pndef{e13/cifar100-20t-alr0.003/uniform/adamw0.05/shared/drop}{54.2}
\pndef{e13/cifar100-20t-alr0.003/uniform/adamw0.05/shared/dropsd}{2.9}
\pndef{e13/cifar100-20t-alr0.003/uniform/adamw0.05/shared/jl}{83.9}
\pndef{e13/cifar100-20t-alr0.003/uniform/adamw0.05/shared/jlsd}{1.5}
\pndef{e13/cifar100-20t-alr0.003/uniform/adamw0.05/shared/n}{5}
\pndef{e13/cifar100-20t-alr0.003/uniform/adamw0.05/shared/norm}{0.872}
\pndef{e13/cifar100-20t-alr0.003/uniform/adamw0.05/shared/normlast}{0.986}
\pndef{e13/cifar100-20t-alr0.003/uniform/adamw0.05/shared/normlastsd}{0.000}
\pndef{e13/cifar100-20t-alr0.003/uniform/adamw0.05/shared/normsd}{0.000}
\pndef{e13/cifar100-20t-alr0.003/uniform/adamw0.05/shared/probe}{73.9}
\pndef{e13/cifar100-20t-alr0.003/uniform/adamw0.05/shared/probesd}{1.5}
\pndef{e13/cifar100-20t-alr0.003/uniform/adamw0.05/shared/seeds}{34.1, 27.9, 34.4, 30.8, 35.0}
\pndef{e13/cifar100-20t-alr0.01/er/adaml21e-4/shared/acc}{69.3}
\pndef{e13/cifar100-20t-alr0.01/er/adaml21e-4/shared/accsd}{0.9}
\pndef{e13/cifar100-20t-alr0.01/er/adaml21e-4/shared/drop}{5.8}
\pndef{e13/cifar100-20t-alr0.01/er/adaml21e-4/shared/dropsd}{0.7}
\pndef{e13/cifar100-20t-alr0.01/er/adaml21e-4/shared/jl}{74.8}
\pndef{e13/cifar100-20t-alr0.01/er/adaml21e-4/shared/jlsd}{0.4}
\pndef{e13/cifar100-20t-alr0.01/er/adaml21e-4/shared/n}{5}
\pndef{e13/cifar100-20t-alr0.01/er/adaml21e-4/shared/norm}{1.722}
\pndef{e13/cifar100-20t-alr0.01/er/adaml21e-4/shared/normlast}{0.965}
\pndef{e13/cifar100-20t-alr0.01/er/adaml21e-4/shared/normlastsd}{0.026}
\pndef{e13/cifar100-20t-alr0.01/er/adaml21e-4/shared/normsd}{0.031}
\pndef{e13/cifar100-20t-alr0.01/er/adaml21e-4/shared/probe}{74.2}
\pndef{e13/cifar100-20t-alr0.01/er/adaml21e-4/shared/probesd}{0.9}
\pndef{e13/cifar100-20t-alr0.01/er/adaml21e-4/shared/seeds}{69.5, 68.6, 70.6, 69.0, 68.5}
\pndef{e13/cifar100-20t-alr0.01/er/adamw0.05/shared/acc}{71.4}
\pndef{e13/cifar100-20t-alr0.01/er/adamw0.05/shared/accsd}{1.2}
\pndef{e13/cifar100-20t-alr0.01/er/adamw0.05/shared/drop}{4.1}
\pndef{e13/cifar100-20t-alr0.01/er/adamw0.05/shared/dropsd}{1.1}
\pndef{e13/cifar100-20t-alr0.01/er/adamw0.05/shared/jl}{75.3}
\pndef{e13/cifar100-20t-alr0.01/er/adamw0.05/shared/jlsd}{1.0}
\pndef{e13/cifar100-20t-alr0.01/er/adamw0.05/shared/n}{5}
\pndef{e13/cifar100-20t-alr0.01/er/adamw0.05/shared/norm}{3.293}
\pndef{e13/cifar100-20t-alr0.01/er/adamw0.05/shared/normlast}{1.253}
\pndef{e13/cifar100-20t-alr0.01/er/adamw0.05/shared/normlastsd}{0.019}
\pndef{e13/cifar100-20t-alr0.01/er/adamw0.05/shared/normsd}{0.075}
\pndef{e13/cifar100-20t-alr0.01/er/adamw0.05/shared/probe}{76.9}
\pndef{e13/cifar100-20t-alr0.01/er/adamw0.05/shared/probesd}{1.1}
\pndef{e13/cifar100-20t-alr0.01/er/adamw0.05/shared/seeds}{71.4, 71.7, 70.6, 73.2, 69.9}
\pndef{e13/cifar100-20t-alr0.01/lwf/adaml21e-4/shared/acc}{59.2}
\pndef{e13/cifar100-20t-alr0.01/lwf/adaml21e-4/shared/accsd}{0.7}
\pndef{e13/cifar100-20t-alr0.01/lwf/adaml21e-4/shared/drop}{24.5}
\pndef{e13/cifar100-20t-alr0.01/lwf/adaml21e-4/shared/dropsd}{1.3}
\pndef{e13/cifar100-20t-alr0.01/lwf/adaml21e-4/shared/jl}{82.5}
\pndef{e13/cifar100-20t-alr0.01/lwf/adaml21e-4/shared/jlsd}{1.2}
\pndef{e13/cifar100-20t-alr0.01/lwf/adaml21e-4/shared/n}{5}
\pndef{e13/cifar100-20t-alr0.01/lwf/adaml21e-4/shared/norm}{0.613}
\pndef{e13/cifar100-20t-alr0.01/lwf/adaml21e-4/shared/normlast}{1.025}
\pndef{e13/cifar100-20t-alr0.01/lwf/adaml21e-4/shared/normlastsd}{0.036}
\pndef{e13/cifar100-20t-alr0.01/lwf/adaml21e-4/shared/normsd}{0.021}
\pndef{e13/cifar100-20t-alr0.01/lwf/adaml21e-4/shared/probe}{77.6}
\pndef{e13/cifar100-20t-alr0.01/lwf/adaml21e-4/shared/probesd}{1.0}
\pndef{e13/cifar100-20t-alr0.01/lwf/adaml21e-4/shared/seeds}{59.6, 60.1, 58.3, 59.1, 59.0}
\pndef{e13/cifar100-20t-alr0.01/lwf/adamw0.05/shared/acc}{69.6}
\pndef{e13/cifar100-20t-alr0.01/lwf/adamw0.05/shared/accsd}{1.1}
\pndef{e13/cifar100-20t-alr0.01/lwf/adamw0.05/shared/drop}{12.2}
\pndef{e13/cifar100-20t-alr0.01/lwf/adamw0.05/shared/dropsd}{1.1}
\pndef{e13/cifar100-20t-alr0.01/lwf/adamw0.05/shared/jl}{81.2}
\pndef{e13/cifar100-20t-alr0.01/lwf/adamw0.05/shared/jlsd}{0.2}
\pndef{e13/cifar100-20t-alr0.01/lwf/adamw0.05/shared/n}{5}
\pndef{e13/cifar100-20t-alr0.01/lwf/adamw0.05/shared/norm}{1.177}
\pndef{e13/cifar100-20t-alr0.01/lwf/adamw0.05/shared/normlast}{1.198}
\pndef{e13/cifar100-20t-alr0.01/lwf/adamw0.05/shared/normlastsd}{0.017}
\pndef{e13/cifar100-20t-alr0.01/lwf/adamw0.05/shared/normsd}{0.022}
\pndef{e13/cifar100-20t-alr0.01/lwf/adamw0.05/shared/probe}{80.3}
\pndef{e13/cifar100-20t-alr0.01/lwf/adamw0.05/shared/probesd}{0.4}
\pndef{e13/cifar100-20t-alr0.01/lwf/adamw0.05/shared/seeds}{70.8, 68.2, 69.9, 68.9, 70.3}
\pndef{e13/cifar100-20t-alr0.01/uniform/adaml21e-4/shared/acc}{24.2}
\pndef{e13/cifar100-20t-alr0.01/uniform/adaml21e-4/shared/accsd}{1.0}
\pndef{e13/cifar100-20t-alr0.01/uniform/adaml21e-4/shared/drop}{61.1}
\pndef{e13/cifar100-20t-alr0.01/uniform/adaml21e-4/shared/dropsd}{1.4}
\pndef{e13/cifar100-20t-alr0.01/uniform/adaml21e-4/shared/jl}{82.2}
\pndef{e13/cifar100-20t-alr0.01/uniform/adaml21e-4/shared/jlsd}{0.4}
\pndef{e13/cifar100-20t-alr0.01/uniform/adaml21e-4/shared/n}{5}
\pndef{e13/cifar100-20t-alr0.01/uniform/adaml21e-4/shared/norm}{0.000}
\pndef{e13/cifar100-20t-alr0.01/uniform/adaml21e-4/shared/normlast}{0.000}
\pndef{e13/cifar100-20t-alr0.01/uniform/adaml21e-4/shared/normlastsd}{0.000}
\pndef{e13/cifar100-20t-alr0.01/uniform/adaml21e-4/shared/normsd}{0.000}
\pndef{e13/cifar100-20t-alr0.01/uniform/adaml21e-4/shared/probe}{70.6}
\pndef{e13/cifar100-20t-alr0.01/uniform/adaml21e-4/shared/probesd}{1.1}
\pndef{e13/cifar100-20t-alr0.01/uniform/adaml21e-4/shared/seeds}{24.9, 24.0, 24.9, 24.5, 22.5}
\pndef{e13/cifar100-20t-alr0.01/uniform/adamw0.05/shared/acc}{33.3}
\pndef{e13/cifar100-20t-alr0.01/uniform/adamw0.05/shared/accsd}{3.3}
\pndef{e13/cifar100-20t-alr0.01/uniform/adamw0.05/shared/drop}{50.5}
\pndef{e13/cifar100-20t-alr0.01/uniform/adamw0.05/shared/dropsd}{3.1}
\pndef{e13/cifar100-20t-alr0.01/uniform/adamw0.05/shared/jl}{81.3}
\pndef{e13/cifar100-20t-alr0.01/uniform/adamw0.05/shared/jlsd}{1.1}
\pndef{e13/cifar100-20t-alr0.01/uniform/adamw0.05/shared/n}{5}
\pndef{e13/cifar100-20t-alr0.01/uniform/adamw0.05/shared/norm}{0.647}
\pndef{e13/cifar100-20t-alr0.01/uniform/adamw0.05/shared/normlast}{0.954}
\pndef{e13/cifar100-20t-alr0.01/uniform/adamw0.05/shared/normlastsd}{0.000}
\pndef{e13/cifar100-20t-alr0.01/uniform/adamw0.05/shared/normsd}{0.000}
\pndef{e13/cifar100-20t-alr0.01/uniform/adamw0.05/shared/probe}{73.7}
\pndef{e13/cifar100-20t-alr0.01/uniform/adamw0.05/shared/probesd}{1.1}
\pndef{e13/cifar100-20t-alr0.01/uniform/adamw0.05/shared/seeds}{35.0, 33.8, 37.5, 29.3, 30.7}
\pndef{e13/cifar100-20t-keep/er/adam0/shared/acc}{80.7}
\pndef{e13/cifar100-20t-keep/er/adam0/shared/accsd}{0.6}
\pndef{e13/cifar100-20t-keep/er/adam0/shared/drop}{4.3}
\pndef{e13/cifar100-20t-keep/er/adam0/shared/dropsd}{0.6}
\pndef{e13/cifar100-20t-keep/er/adam0/shared/jl}{84.7}
\pndef{e13/cifar100-20t-keep/er/adam0/shared/jlsd}{0.3}
\pndef{e13/cifar100-20t-keep/er/adam0/shared/n}{10}
\pndef{e13/cifar100-20t-keep/er/adam0/shared/norm}{1.432}
\pndef{e13/cifar100-20t-keep/er/adam0/shared/normlast}{1.029}
\pndef{e13/cifar100-20t-keep/er/adam0/shared/normlastsd}{0.010}
\pndef{e13/cifar100-20t-keep/er/adam0/shared/normsd}{0.009}
\pndef{e13/cifar100-20t-keep/er/adam0/shared/probe}{85.7}
\pndef{e13/cifar100-20t-keep/er/adam0/shared/probesd}{0.6}
\pndef{e13/cifar100-20t-keep/er/adam0/shared/seeds}{79.5, 80.6, 81.6, 80.5, 80.7, 80.6, 80.6, 80.3, 80.7, 81.7}
\pndef{e13/cifar100-20t-keep/er/adaml21e-4/shared/acc}{78.7}
\pndef{e13/cifar100-20t-keep/er/adaml21e-4/shared/accsd}{1.4}
\pndef{e13/cifar100-20t-keep/er/adaml21e-4/shared/drop}{6.3}
\pndef{e13/cifar100-20t-keep/er/adaml21e-4/shared/dropsd}{0.9}
\pndef{e13/cifar100-20t-keep/er/adaml21e-4/shared/jl}{84.7}
\pndef{e13/cifar100-20t-keep/er/adaml21e-4/shared/jlsd}{0.6}
\pndef{e13/cifar100-20t-keep/er/adaml21e-4/shared/n}{10}
\pndef{e13/cifar100-20t-keep/er/adaml21e-4/shared/norm}{1.435}
\pndef{e13/cifar100-20t-keep/er/adaml21e-4/shared/normlast}{1.015}
\pndef{e13/cifar100-20t-keep/er/adaml21e-4/shared/normlastsd}{0.007}
\pndef{e13/cifar100-20t-keep/er/adaml21e-4/shared/normsd}{0.031}
\pndef{e13/cifar100-20t-keep/er/adaml21e-4/shared/probe}{84.3}
\pndef{e13/cifar100-20t-keep/er/adaml21e-4/shared/probesd}{0.9}
\pndef{e13/cifar100-20t-keep/er/adaml21e-4/shared/seeds}{77.0, 77.6, 80.9, 76.9, 78.1, 79.3, 80.3, 77.7, 79.5, 79.3}
\pndef{e13/cifar100-20t-keep/er/adamw0.05/shared/acc}{80.7}
\pndef{e13/cifar100-20t-keep/er/adamw0.05/shared/accsd}{0.7}
\pndef{e13/cifar100-20t-keep/er/adamw0.05/shared/drop}{4.4}
\pndef{e13/cifar100-20t-keep/er/adamw0.05/shared/dropsd}{0.6}
\pndef{e13/cifar100-20t-keep/er/adamw0.05/shared/jl}{84.9}
\pndef{e13/cifar100-20t-keep/er/adamw0.05/shared/jlsd}{0.5}
\pndef{e13/cifar100-20t-keep/er/adamw0.05/shared/n}{10}
\pndef{e13/cifar100-20t-keep/er/adamw0.05/shared/norm}{1.399}
\pndef{e13/cifar100-20t-keep/er/adamw0.05/shared/normlast}{1.024}
\pndef{e13/cifar100-20t-keep/er/adamw0.05/shared/normlastsd}{0.007}
\pndef{e13/cifar100-20t-keep/er/adamw0.05/shared/normsd}{0.012}
\pndef{e13/cifar100-20t-keep/er/adamw0.05/shared/probe}{85.5}
\pndef{e13/cifar100-20t-keep/er/adamw0.05/shared/probesd}{0.5}
\pndef{e13/cifar100-20t-keep/er/adamw0.05/shared/seeds}{79.8, 80.3, 82.0, 80.7, 80.2, 80.3, 81.1, 80.1, 80.7, 81.6}
\pndef{e13/cifar100-20t-keep/lwf/adam0/shared/acc}{71.3}
\pndef{e13/cifar100-20t-keep/lwf/adam0/shared/accsd}{1.9}
\pndef{e13/cifar100-20t-keep/lwf/adam0/shared/drop}{16.6}
\pndef{e13/cifar100-20t-keep/lwf/adam0/shared/dropsd}{1.8}
\pndef{e13/cifar100-20t-keep/lwf/adam0/shared/jl}{87.0}
\pndef{e13/cifar100-20t-keep/lwf/adam0/shared/jlsd}{0.3}
\pndef{e13/cifar100-20t-keep/lwf/adam0/shared/n}{10}
\pndef{e13/cifar100-20t-keep/lwf/adam0/shared/norm}{0.900}
\pndef{e13/cifar100-20t-keep/lwf/adam0/shared/normlast}{1.002}
\pndef{e13/cifar100-20t-keep/lwf/adam0/shared/normlastsd}{0.004}
\pndef{e13/cifar100-20t-keep/lwf/adam0/shared/normsd}{0.004}
\pndef{e13/cifar100-20t-keep/lwf/adam0/shared/probe}{85.9}
\pndef{e13/cifar100-20t-keep/lwf/adam0/shared/probesd}{0.4}
\pndef{e13/cifar100-20t-keep/lwf/adam0/shared/seeds}{71.0, 68.5, 71.7, 70.6, 72.4, 70.0, 73.2, 69.8, 70.9, 75.0}
\pndef{e13/cifar100-20t-keep/lwf/adam0/shared_reinit/acc}{71.1}
\pndef{e13/cifar100-20t-keep/lwf/adam0/shared_reinit/accsd}{1.2}
\pndef{e13/cifar100-20t-keep/lwf/adam0/shared_reinit/drop}{17.0}
\pndef{e13/cifar100-20t-keep/lwf/adam0/shared_reinit/dropsd}{1.4}
\pndef{e13/cifar100-20t-keep/lwf/adam0/shared_reinit/jl}{87.3}
\pndef{e13/cifar100-20t-keep/lwf/adam0/shared_reinit/jlsd}{0.3}
\pndef{e13/cifar100-20t-keep/lwf/adam0/shared_reinit/n}{5}
\pndef{e13/cifar100-20t-keep/lwf/adam0/shared_reinit/norm}{0.903}
\pndef{e13/cifar100-20t-keep/lwf/adam0/shared_reinit/normlast}{1.003}
\pndef{e13/cifar100-20t-keep/lwf/adam0/shared_reinit/normlastsd}{0.003}
\pndef{e13/cifar100-20t-keep/lwf/adam0/shared_reinit/normsd}{0.003}
\pndef{e13/cifar100-20t-keep/lwf/adam0/shared_reinit/probe}{85.9}
\pndef{e13/cifar100-20t-keep/lwf/adam0/shared_reinit/probesd}{0.5}
\pndef{e13/cifar100-20t-keep/lwf/adam0/shared_reinit/seeds}{72.0, 70.4, 72.0, 69.4, 71.7}
\pndef{e13/cifar100-20t-keep/lwf/adaml21e-4/shared/acc}{61.6}
\pndef{e13/cifar100-20t-keep/lwf/adaml21e-4/shared/accsd}{3.2}
\pndef{e13/cifar100-20t-keep/lwf/adaml21e-4/shared/drop}{27.3}
\pndef{e13/cifar100-20t-keep/lwf/adaml21e-4/shared/dropsd}{3.1}
\pndef{e13/cifar100-20t-keep/lwf/adaml21e-4/shared/jl}{87.6}
\pndef{e13/cifar100-20t-keep/lwf/adaml21e-4/shared/jlsd}{0.4}
\pndef{e13/cifar100-20t-keep/lwf/adaml21e-4/shared/n}{10}
\pndef{e13/cifar100-20t-keep/lwf/adaml21e-4/shared/norm}{0.930}
\pndef{e13/cifar100-20t-keep/lwf/adaml21e-4/shared/normlast}{1.012}
\pndef{e13/cifar100-20t-keep/lwf/adaml21e-4/shared/normlastsd}{0.008}
\pndef{e13/cifar100-20t-keep/lwf/adaml21e-4/shared/normsd}{0.012}
\pndef{e13/cifar100-20t-keep/lwf/adaml21e-4/shared/probe}{84.2}
\pndef{e13/cifar100-20t-keep/lwf/adaml21e-4/shared/probesd}{1.0}
\pndef{e13/cifar100-20t-keep/lwf/adaml21e-4/shared/seeds}{57.5, 58.7, 66.4, 60.3, 63.2, 60.3, 64.6, 57.5, 63.5, 64.2}
\pndef{e13/cifar100-20t-keep/lwf/adaml21e-4/shared_reinit/acc}{62.3}
\pndef{e13/cifar100-20t-keep/lwf/adaml21e-4/shared_reinit/accsd}{2.9}
\pndef{e13/cifar100-20t-keep/lwf/adaml21e-4/shared_reinit/drop}{27.0}
\pndef{e13/cifar100-20t-keep/lwf/adaml21e-4/shared_reinit/dropsd}{2.9}
\pndef{e13/cifar100-20t-keep/lwf/adaml21e-4/shared_reinit/jl}{87.9}
\pndef{e13/cifar100-20t-keep/lwf/adaml21e-4/shared_reinit/jlsd}{0.3}
\pndef{e13/cifar100-20t-keep/lwf/adaml21e-4/shared_reinit/n}{5}
\pndef{e13/cifar100-20t-keep/lwf/adaml21e-4/shared_reinit/norm}{1.000}
\pndef{e13/cifar100-20t-keep/lwf/adaml21e-4/shared_reinit/normlast}{1.022}
\pndef{e13/cifar100-20t-keep/lwf/adaml21e-4/shared_reinit/normlastsd}{0.010}
\pndef{e13/cifar100-20t-keep/lwf/adaml21e-4/shared_reinit/normsd}{0.005}
\pndef{e13/cifar100-20t-keep/lwf/adaml21e-4/shared_reinit/probe}{84.8}
\pndef{e13/cifar100-20t-keep/lwf/adaml21e-4/shared_reinit/probesd}{0.7}
\pndef{e13/cifar100-20t-keep/lwf/adaml21e-4/shared_reinit/seeds}{64.9, 59.9, 65.9, 59.6, 61.1}
\pndef{e13/cifar100-20t-keep/lwf/adamw0.05/shared/acc}{70.3}
\pndef{e13/cifar100-20t-keep/lwf/adamw0.05/shared/accsd}{2.0}
\pndef{e13/cifar100-20t-keep/lwf/adamw0.05/shared/drop}{17.8}
\pndef{e13/cifar100-20t-keep/lwf/adamw0.05/shared/dropsd}{1.9}
\pndef{e13/cifar100-20t-keep/lwf/adamw0.05/shared/jl}{87.2}
\pndef{e13/cifar100-20t-keep/lwf/adamw0.05/shared/jlsd}{0.3}
\pndef{e13/cifar100-20t-keep/lwf/adamw0.05/shared/n}{10}
\pndef{e13/cifar100-20t-keep/lwf/adamw0.05/shared/norm}{0.865}
\pndef{e13/cifar100-20t-keep/lwf/adamw0.05/shared/normlast}{1.000}
\pndef{e13/cifar100-20t-keep/lwf/adamw0.05/shared/normlastsd}{0.004}
\pndef{e13/cifar100-20t-keep/lwf/adamw0.05/shared/normsd}{0.005}
\pndef{e13/cifar100-20t-keep/lwf/adamw0.05/shared/probe}{85.9}
\pndef{e13/cifar100-20t-keep/lwf/adamw0.05/shared/probesd}{0.5}
\pndef{e13/cifar100-20t-keep/lwf/adamw0.05/shared/seeds}{70.0, 68.0, 70.9, 70.4, 69.8, 70.1, 72.3, 66.8, 71.6, 73.4}
\pndef{e13/cifar100-20t-keep/lwf/adamw0.05/shared_reinit/acc}{70.2}
\pndef{e13/cifar100-20t-keep/lwf/adamw0.05/shared_reinit/accsd}{0.9}
\pndef{e13/cifar100-20t-keep/lwf/adamw0.05/shared_reinit/drop}{17.8}
\pndef{e13/cifar100-20t-keep/lwf/adamw0.05/shared_reinit/dropsd}{1.0}
\pndef{e13/cifar100-20t-keep/lwf/adamw0.05/shared_reinit/jl}{87.1}
\pndef{e13/cifar100-20t-keep/lwf/adamw0.05/shared_reinit/jlsd}{0.1}
\pndef{e13/cifar100-20t-keep/lwf/adamw0.05/shared_reinit/n}{5}
\pndef{e13/cifar100-20t-keep/lwf/adamw0.05/shared_reinit/norm}{0.868}
\pndef{e13/cifar100-20t-keep/lwf/adamw0.05/shared_reinit/normlast}{0.998}
\pndef{e13/cifar100-20t-keep/lwf/adamw0.05/shared_reinit/normlastsd}{0.006}
\pndef{e13/cifar100-20t-keep/lwf/adamw0.05/shared_reinit/normsd}{0.004}
\pndef{e13/cifar100-20t-keep/lwf/adamw0.05/shared_reinit/probe}{86.2}
\pndef{e13/cifar100-20t-keep/lwf/adamw0.05/shared_reinit/probesd}{0.3}
\pndef{e13/cifar100-20t-keep/lwf/adamw0.05/shared_reinit/seeds}{71.7, 69.8, 70.3, 70.1, 69.1}
\pndef{e13/cifar100-20t-keep/uniform/adam0/shared/acc}{32.7}
\pndef{e13/cifar100-20t-keep/uniform/adam0/shared/accsd}{2.2}
\pndef{e13/cifar100-20t-keep/uniform/adam0/shared/drop}{56.6}
\pndef{e13/cifar100-20t-keep/uniform/adam0/shared/dropsd}{2.6}
\pndef{e13/cifar100-20t-keep/uniform/adam0/shared/jl}{86.5}
\pndef{e13/cifar100-20t-keep/uniform/adam0/shared/jlsd}{0.4}
\pndef{e13/cifar100-20t-keep/uniform/adam0/shared/n}{10}
\pndef{e13/cifar100-20t-keep/uniform/adam0/shared/norm}{1.050}
\pndef{e13/cifar100-20t-keep/uniform/adam0/shared/normlast}{1.037}
\pndef{e13/cifar100-20t-keep/uniform/adam0/shared/normlastsd}{0.006}
\pndef{e13/cifar100-20t-keep/uniform/adam0/shared/normsd}{0.003}
\pndef{e13/cifar100-20t-keep/uniform/adam0/shared/probe}{76.6}
\pndef{e13/cifar100-20t-keep/uniform/adam0/shared/probesd}{0.6}
\pndef{e13/cifar100-20t-keep/uniform/adam0/shared/seeds}{29.2, 36.2, 32.8, 35.1, 32.6, 29.5, 33.1, 33.7, 33.5, 31.6}
\pndef{e13/cifar100-20t-keep/uniform/adam0/shared_reinit/acc}{37.1}
\pndef{e13/cifar100-20t-keep/uniform/adam0/shared_reinit/accsd}{1.8}
\pndef{e13/cifar100-20t-keep/uniform/adam0/shared_reinit/drop}{52.4}
\pndef{e13/cifar100-20t-keep/uniform/adam0/shared_reinit/dropsd}{1.4}
\pndef{e13/cifar100-20t-keep/uniform/adam0/shared_reinit/jl}{86.8}
\pndef{e13/cifar100-20t-keep/uniform/adam0/shared_reinit/jlsd}{0.6}
\pndef{e13/cifar100-20t-keep/uniform/adam0/shared_reinit/n}{5}
\pndef{e13/cifar100-20t-keep/uniform/adam0/shared_reinit/norm}{1.049}
\pndef{e13/cifar100-20t-keep/uniform/adam0/shared_reinit/normlast}{1.037}
\pndef{e13/cifar100-20t-keep/uniform/adam0/shared_reinit/normlastsd}{0.009}
\pndef{e13/cifar100-20t-keep/uniform/adam0/shared_reinit/normsd}{0.003}
\pndef{e13/cifar100-20t-keep/uniform/adam0/shared_reinit/probe}{76.7}
\pndef{e13/cifar100-20t-keep/uniform/adam0/shared_reinit/probesd}{0.5}
\pndef{e13/cifar100-20t-keep/uniform/adam0/shared_reinit/seeds}{37.5, 37.5, 39.6, 35.6, 35.2}
\pndef{e13/cifar100-20t-keep/uniform/adaml21e-4/shared/acc}{28.1}
\pndef{e13/cifar100-20t-keep/uniform/adaml21e-4/shared/accsd}{2.8}
\pndef{e13/cifar100-20t-keep/uniform/adaml21e-4/shared/drop}{60.7}
\pndef{e13/cifar100-20t-keep/uniform/adaml21e-4/shared/dropsd}{2.8}
\pndef{e13/cifar100-20t-keep/uniform/adaml21e-4/shared/jl}{85.8}
\pndef{e13/cifar100-20t-keep/uniform/adaml21e-4/shared/jlsd}{0.5}
\pndef{e13/cifar100-20t-keep/uniform/adaml21e-4/shared/n}{10}
\pndef{e13/cifar100-20t-keep/uniform/adaml21e-4/shared/norm}{0.948}
\pndef{e13/cifar100-20t-keep/uniform/adaml21e-4/shared/normlast}{1.016}
\pndef{e13/cifar100-20t-keep/uniform/adaml21e-4/shared/normlastsd}{0.003}
\pndef{e13/cifar100-20t-keep/uniform/adaml21e-4/shared/normsd}{0.012}
\pndef{e13/cifar100-20t-keep/uniform/adaml21e-4/shared/probe}{72.4}
\pndef{e13/cifar100-20t-keep/uniform/adaml21e-4/shared/probesd}{1.0}
\pndef{e13/cifar100-20t-keep/uniform/adaml21e-4/shared/seeds}{32.6, 24.7, 29.6, 26.3, 29.1, 27.0, 27.8, 27.7, 32.0, 24.3}
\pndef{e13/cifar100-20t-keep/uniform/adaml21e-4/shared_reinit/acc}{27.2}
\pndef{e13/cifar100-20t-keep/uniform/adaml21e-4/shared_reinit/accsd}{2.0}
\pndef{e13/cifar100-20t-keep/uniform/adaml21e-4/shared_reinit/drop}{62.3}
\pndef{e13/cifar100-20t-keep/uniform/adaml21e-4/shared_reinit/dropsd}{2.4}
\pndef{e13/cifar100-20t-keep/uniform/adaml21e-4/shared_reinit/jl}{86.3}
\pndef{e13/cifar100-20t-keep/uniform/adaml21e-4/shared_reinit/jlsd}{0.5}
\pndef{e13/cifar100-20t-keep/uniform/adaml21e-4/shared_reinit/n}{5}
\pndef{e13/cifar100-20t-keep/uniform/adaml21e-4/shared_reinit/norm}{0.943}
\pndef{e13/cifar100-20t-keep/uniform/adaml21e-4/shared_reinit/normlast}{1.023}
\pndef{e13/cifar100-20t-keep/uniform/adaml21e-4/shared_reinit/normlastsd}{0.014}
\pndef{e13/cifar100-20t-keep/uniform/adaml21e-4/shared_reinit/normsd}{0.011}
\pndef{e13/cifar100-20t-keep/uniform/adaml21e-4/shared_reinit/probe}{73.8}
\pndef{e13/cifar100-20t-keep/uniform/adaml21e-4/shared_reinit/probesd}{1.3}
\pndef{e13/cifar100-20t-keep/uniform/adaml21e-4/shared_reinit/seeds}{27.7, 28.5, 23.7, 27.8, 28.0}
\pndef{e13/cifar100-20t-keep/uniform/adamw0.05/shared/acc}{33.2}
\pndef{e13/cifar100-20t-keep/uniform/adamw0.05/shared/accsd}{3.3}
\pndef{e13/cifar100-20t-keep/uniform/adamw0.05/shared/drop}{56.2}
\pndef{e13/cifar100-20t-keep/uniform/adamw0.05/shared/dropsd}{3.7}
\pndef{e13/cifar100-20t-keep/uniform/adamw0.05/shared/jl}{86.6}
\pndef{e13/cifar100-20t-keep/uniform/adamw0.05/shared/jlsd}{0.5}
\pndef{e13/cifar100-20t-keep/uniform/adamw0.05/shared/n}{10}
\pndef{e13/cifar100-20t-keep/uniform/adamw0.05/shared/norm}{1.003}
\pndef{e13/cifar100-20t-keep/uniform/adamw0.05/shared/normlast}{1.030}
\pndef{e13/cifar100-20t-keep/uniform/adamw0.05/shared/normlastsd}{0.006}
\pndef{e13/cifar100-20t-keep/uniform/adamw0.05/shared/normsd}{0.003}
\pndef{e13/cifar100-20t-keep/uniform/adamw0.05/shared/probe}{76.5}
\pndef{e13/cifar100-20t-keep/uniform/adamw0.05/shared/probesd}{0.8}
\pndef{e13/cifar100-20t-keep/uniform/adamw0.05/shared/seeds}{32.6, 33.0, 33.6, 37.1, 36.8, 26.5, 33.9, 29.6, 36.5, 32.5}
\pndef{e13/cifar100-20t-keep/uniform/adamw0.05/shared_reinit/acc}{32.3}
\pndef{e13/cifar100-20t-keep/uniform/adamw0.05/shared_reinit/accsd}{3.2}
\pndef{e13/cifar100-20t-keep/uniform/adamw0.05/shared_reinit/drop}{57.2}
\pndef{e13/cifar100-20t-keep/uniform/adamw0.05/shared_reinit/dropsd}{3.7}
\pndef{e13/cifar100-20t-keep/uniform/adamw0.05/shared_reinit/jl}{86.6}
\pndef{e13/cifar100-20t-keep/uniform/adamw0.05/shared_reinit/jlsd}{0.5}
\pndef{e13/cifar100-20t-keep/uniform/adamw0.05/shared_reinit/n}{5}
\pndef{e13/cifar100-20t-keep/uniform/adamw0.05/shared_reinit/norm}{1.002}
\pndef{e13/cifar100-20t-keep/uniform/adamw0.05/shared_reinit/normlast}{1.030}
\pndef{e13/cifar100-20t-keep/uniform/adamw0.05/shared_reinit/normlastsd}{0.005}
\pndef{e13/cifar100-20t-keep/uniform/adamw0.05/shared_reinit/normsd}{0.003}
\pndef{e13/cifar100-20t-keep/uniform/adamw0.05/shared_reinit/probe}{76.6}
\pndef{e13/cifar100-20t-keep/uniform/adamw0.05/shared_reinit/probesd}{1.0}
\pndef{e13/cifar100-20t-keep/uniform/adamw0.05/shared_reinit/seeds}{29.9, 33.0, 35.1, 28.0, 35.3}
\pndef{e13/cifar100-20t/der/adam0/shared/acc}{77.6}
\pndef{e13/cifar100-20t/der/adam0/shared/accsd}{0.9}
\pndef{e13/cifar100-20t/der/adam0/shared/drop}{3.7}
\pndef{e13/cifar100-20t/der/adam0/shared/dropsd}{0.8}
\pndef{e13/cifar100-20t/der/adam0/shared/jl}{81.1}
\pndef{e13/cifar100-20t/der/adam0/shared/jlsd}{0.4}
\pndef{e13/cifar100-20t/der/adam0/shared/n}{5}
\pndef{e13/cifar100-20t/der/adam0/shared/norm}{1.445}
\pndef{e13/cifar100-20t/der/adam0/shared/normlast}{1.107}
\pndef{e13/cifar100-20t/der/adam0/shared/normlastsd}{0.010}
\pndef{e13/cifar100-20t/der/adam0/shared/normsd}{0.007}
\pndef{e13/cifar100-20t/der/adam0/shared/probe}{82.2}
\pndef{e13/cifar100-20t/der/adam0/shared/probesd}{0.6}
\pndef{e13/cifar100-20t/der/adam0/shared/seeds}{77.5, 76.9, 79.1, 77.8, 77.0}
\pndef{e13/cifar100-20t/der/adaml21e-4/shared/acc}{73.8}
\pndef{e13/cifar100-20t/der/adaml21e-4/shared/accsd}{0.4}
\pndef{e13/cifar100-20t/der/adaml21e-4/shared/drop}{6.0}
\pndef{e13/cifar100-20t/der/adaml21e-4/shared/dropsd}{0.6}
\pndef{e13/cifar100-20t/der/adaml21e-4/shared/jl}{79.5}
\pndef{e13/cifar100-20t/der/adaml21e-4/shared/jlsd}{0.5}
\pndef{e13/cifar100-20t/der/adaml21e-4/shared/n}{5}
\pndef{e13/cifar100-20t/der/adaml21e-4/shared/norm}{1.588}
\pndef{e13/cifar100-20t/der/adaml21e-4/shared/normlast}{1.143}
\pndef{e13/cifar100-20t/der/adaml21e-4/shared/normlastsd}{0.014}
\pndef{e13/cifar100-20t/der/adaml21e-4/shared/normsd}{0.022}
\pndef{e13/cifar100-20t/der/adaml21e-4/shared/probe}{80.1}
\pndef{e13/cifar100-20t/der/adaml21e-4/shared/probesd}{0.6}
\pndef{e13/cifar100-20t/der/adaml21e-4/shared/seeds}{73.4, 73.6, 74.5, 73.9, 73.8}
\pndef{e13/cifar100-20t/der/adaml25e-4/shared/acc}{69.4}
\pndef{e13/cifar100-20t/der/adaml25e-4/shared/accsd}{1.4}
\pndef{e13/cifar100-20t/der/adaml25e-4/shared/drop}{7.8}
\pndef{e13/cifar100-20t/der/adaml25e-4/shared/dropsd}{1.0}
\pndef{e13/cifar100-20t/der/adaml25e-4/shared/jl}{76.8}
\pndef{e13/cifar100-20t/der/adaml25e-4/shared/jlsd}{0.6}
\pndef{e13/cifar100-20t/der/adaml25e-4/shared/n}{5}
\pndef{e13/cifar100-20t/der/adaml25e-4/shared/norm}{1.580}
\pndef{e13/cifar100-20t/der/adaml25e-4/shared/normlast}{1.126}
\pndef{e13/cifar100-20t/der/adaml25e-4/shared/normlastsd}{0.047}
\pndef{e13/cifar100-20t/der/adaml25e-4/shared/normsd}{0.027}
\pndef{e13/cifar100-20t/der/adaml25e-4/shared/probe}{77.4}
\pndef{e13/cifar100-20t/der/adaml25e-4/shared/probesd}{0.9}
\pndef{e13/cifar100-20t/der/adaml25e-4/shared/seeds}{69.4, 67.4, 71.0, 68.6, 70.4}
\pndef{e13/cifar100-20t/der/adamw0.05/shared/acc}{77.7}
\pndef{e13/cifar100-20t/der/adamw0.05/shared/accsd}{0.7}
\pndef{e13/cifar100-20t/der/adamw0.05/shared/drop}{3.7}
\pndef{e13/cifar100-20t/der/adamw0.05/shared/dropsd}{0.7}
\pndef{e13/cifar100-20t/der/adamw0.05/shared/jl}{81.2}
\pndef{e13/cifar100-20t/der/adamw0.05/shared/jlsd}{0.3}
\pndef{e13/cifar100-20t/der/adamw0.05/shared/n}{5}
\pndef{e13/cifar100-20t/der/adamw0.05/shared/norm}{1.439}
\pndef{e13/cifar100-20t/der/adamw0.05/shared/normlast}{1.094}
\pndef{e13/cifar100-20t/der/adamw0.05/shared/normlastsd}{0.018}
\pndef{e13/cifar100-20t/der/adamw0.05/shared/normsd}{0.007}
\pndef{e13/cifar100-20t/der/adamw0.05/shared/probe}{82.1}
\pndef{e13/cifar100-20t/der/adamw0.05/shared/probesd}{0.5}
\pndef{e13/cifar100-20t/der/adamw0.05/shared/seeds}{78.1, 76.9, 78.7, 77.5, 77.2}
\pndef{e13/cifar100-20t/der/sgd1e-4/shared/acc}{76.2}
\pndef{e13/cifar100-20t/der/sgd1e-4/shared/accsd}{0.2}
\pndef{e13/cifar100-20t/der/sgd1e-4/shared/drop}{2.7}
\pndef{e13/cifar100-20t/der/sgd1e-4/shared/dropsd}{0.2}
\pndef{e13/cifar100-20t/der/sgd1e-4/shared/jl}{78.7}
\pndef{e13/cifar100-20t/der/sgd1e-4/shared/jlsd}{0.2}
\pndef{e13/cifar100-20t/der/sgd1e-4/shared/n}{5}
\pndef{e13/cifar100-20t/der/sgd1e-4/shared/norm}{1.082}
\pndef{e13/cifar100-20t/der/sgd1e-4/shared/normlast}{1.031}
\pndef{e13/cifar100-20t/der/sgd1e-4/shared/normlastsd}{0.009}
\pndef{e13/cifar100-20t/der/sgd1e-4/shared/normsd}{0.005}
\pndef{e13/cifar100-20t/der/sgd1e-4/shared/probe}{79.6}
\pndef{e13/cifar100-20t/der/sgd1e-4/shared/probesd}{0.3}
\pndef{e13/cifar100-20t/der/sgd1e-4/shared/seeds}{75.9, 76.3, 76.4, 76.0, 76.3}
\pndef{e13/cifar100-20t/er/adam0/separate/acc}{77.2}
\pndef{e13/cifar100-20t/er/adam0/separate/accsd}{0.8}
\pndef{e13/cifar100-20t/er/adam0/separate/drop}{5.2}
\pndef{e13/cifar100-20t/er/adam0/separate/dropsd}{0.6}
\pndef{e13/cifar100-20t/er/adam0/separate/jl}{82.1}
\pndef{e13/cifar100-20t/er/adam0/separate/jlsd}{0.7}
\pndef{e13/cifar100-20t/er/adam0/separate/n}{5}
\pndef{e13/cifar100-20t/er/adam0/separate/norm}{2.623}
\pndef{e13/cifar100-20t/er/adam0/separate/normlast}{1.218}
\pndef{e13/cifar100-20t/er/adam0/separate/normlastsd}{0.020}
\pndef{e13/cifar100-20t/er/adam0/separate/normsd}{0.033}
\pndef{e13/cifar100-20t/er/adam0/separate/probe}{83.4}
\pndef{e13/cifar100-20t/er/adam0/separate/probesd}{0.8}
\pndef{e13/cifar100-20t/er/adam0/separate/seeds}{76.8, 77.7, 78.3, 76.6, 76.3}
\pndef{e13/cifar100-20t/er/adam0/shared/acc}{77.0}
\pndef{e13/cifar100-20t/er/adam0/shared/accsd}{1.0}
\pndef{e13/cifar100-20t/er/adam0/shared/drop}{5.3}
\pndef{e13/cifar100-20t/er/adam0/shared/dropsd}{0.7}
\pndef{e13/cifar100-20t/er/adam0/shared/jl}{82.1}
\pndef{e13/cifar100-20t/er/adam0/shared/jlsd}{0.6}
\pndef{e13/cifar100-20t/er/adam0/shared/n}{10}
\pndef{e13/cifar100-20t/er/adam0/shared/norm}{2.630}
\pndef{e13/cifar100-20t/er/adam0/shared/normlast}{1.213}
\pndef{e13/cifar100-20t/er/adam0/shared/normlastsd}{0.035}
\pndef{e13/cifar100-20t/er/adam0/shared/normsd}{0.027}
\pndef{e13/cifar100-20t/er/adam0/shared/probe}{83.2}
\pndef{e13/cifar100-20t/er/adam0/shared/probesd}{0.7}
\pndef{e13/cifar100-20t/er/adam0/shared/seeds}{76.4, 76.3, 78.9, 77.0, 76.3, 77.2, 77.5, 75.6, 76.5, 78.6}
\pndef{e13/cifar100-20t/er/adaml21e-3/shared/acc}{60.4}
\pndef{e13/cifar100-20t/er/adaml21e-3/shared/accsd}{0.7}
\pndef{e13/cifar100-20t/er/adaml21e-3/shared/drop}{13.6}
\pndef{e13/cifar100-20t/er/adaml21e-3/shared/dropsd}{1.0}
\pndef{e13/cifar100-20t/er/adaml21e-3/shared/jl}{73.3}
\pndef{e13/cifar100-20t/er/adaml21e-3/shared/jlsd}{1.1}
\pndef{e13/cifar100-20t/er/adaml21e-3/shared/n}{5}
\pndef{e13/cifar100-20t/er/adaml21e-3/shared/norm}{1.342}
\pndef{e13/cifar100-20t/er/adaml21e-3/shared/normlast}{0.891}
\pndef{e13/cifar100-20t/er/adaml21e-3/shared/normlastsd}{0.045}
\pndef{e13/cifar100-20t/er/adaml21e-3/shared/normsd}{0.049}
\pndef{e13/cifar100-20t/er/adaml21e-3/shared/probe}{72.2}
\pndef{e13/cifar100-20t/er/adaml21e-3/shared/probesd}{0.4}
\pndef{e13/cifar100-20t/er/adaml21e-3/shared/seeds}{59.6, 60.7, 60.7, 59.7, 61.2}
\pndef{e13/cifar100-20t/er/adaml21e-4/separate/acc}{72.8}
\pndef{e13/cifar100-20t/er/adaml21e-4/separate/accsd}{1.3}
\pndef{e13/cifar100-20t/er/adaml21e-4/separate/drop}{7.7}
\pndef{e13/cifar100-20t/er/adaml21e-4/separate/dropsd}{0.8}
\pndef{e13/cifar100-20t/er/adaml21e-4/separate/jl}{80.1}
\pndef{e13/cifar100-20t/er/adaml21e-4/separate/jlsd}{0.7}
\pndef{e13/cifar100-20t/er/adaml21e-4/separate/n}{5}
\pndef{e13/cifar100-20t/er/adaml21e-4/separate/norm}{2.483}
\pndef{e13/cifar100-20t/er/adaml21e-4/separate/normlast}{1.184}
\pndef{e13/cifar100-20t/er/adaml21e-4/separate/normlastsd}{0.033}
\pndef{e13/cifar100-20t/er/adaml21e-4/separate/normsd}{0.048}
\pndef{e13/cifar100-20t/er/adaml21e-4/separate/probe}{80.7}
\pndef{e13/cifar100-20t/er/adaml21e-4/separate/probesd}{1.1}
\pndef{e13/cifar100-20t/er/adaml21e-4/separate/seeds}{73.4, 72.5, 74.7, 71.4, 72.1}
\pndef{e13/cifar100-20t/er/adaml21e-4/shared/acc}{73.0}
\pndef{e13/cifar100-20t/er/adaml21e-4/shared/accsd}{1.4}
\pndef{e13/cifar100-20t/er/adaml21e-4/shared/drop}{7.8}
\pndef{e13/cifar100-20t/er/adaml21e-4/shared/dropsd}{1.1}
\pndef{e13/cifar100-20t/er/adaml21e-4/shared/jl}{80.4}
\pndef{e13/cifar100-20t/er/adaml21e-4/shared/jlsd}{0.7}
\pndef{e13/cifar100-20t/er/adaml21e-4/shared/n}{10}
\pndef{e13/cifar100-20t/er/adaml21e-4/shared/norm}{2.490}
\pndef{e13/cifar100-20t/er/adaml21e-4/shared/normlast}{1.199}
\pndef{e13/cifar100-20t/er/adaml21e-4/shared/normlastsd}{0.036}
\pndef{e13/cifar100-20t/er/adaml21e-4/shared/normsd}{0.051}
\pndef{e13/cifar100-20t/er/adaml21e-4/shared/probe}{81.0}
\pndef{e13/cifar100-20t/er/adaml21e-4/shared/probesd}{0.8}
\pndef{e13/cifar100-20t/er/adaml21e-4/shared/seeds}{73.0, 72.6, 75.4, 71.2, 72.1, 72.9, 73.2, 71.7, 73.1, 75.4}
\pndef{e13/cifar100-20t/er/adaml21e-5/shared/acc}{75.4}
\pndef{e13/cifar100-20t/er/adaml21e-5/shared/accsd}{1.2}
\pndef{e13/cifar100-20t/er/adaml21e-5/shared/drop}{5.6}
\pndef{e13/cifar100-20t/er/adaml21e-5/shared/dropsd}{0.9}
\pndef{e13/cifar100-20t/er/adaml21e-5/shared/jl}{80.7}
\pndef{e13/cifar100-20t/er/adaml21e-5/shared/jlsd}{0.6}
\pndef{e13/cifar100-20t/er/adaml21e-5/shared/n}{5}
\pndef{e13/cifar100-20t/er/adaml21e-5/shared/norm}{2.716}
\pndef{e13/cifar100-20t/er/adaml21e-5/shared/normlast}{1.270}
\pndef{e13/cifar100-20t/er/adaml21e-5/shared/normlastsd}{0.041}
\pndef{e13/cifar100-20t/er/adaml21e-5/shared/normsd}{0.028}
\pndef{e13/cifar100-20t/er/adaml21e-5/shared/probe}{82.2}
\pndef{e13/cifar100-20t/er/adaml21e-5/shared/probesd}{0.7}
\pndef{e13/cifar100-20t/er/adaml21e-5/shared/seeds}{74.7, 75.3, 77.4, 74.6, 74.9}
\pndef{e13/cifar100-20t/er/adaml23e-5/shared/acc}{74.6}
\pndef{e13/cifar100-20t/er/adaml23e-5/shared/accsd}{1.2}
\pndef{e13/cifar100-20t/er/adaml23e-5/shared/drop}{6.5}
\pndef{e13/cifar100-20t/er/adaml23e-5/shared/dropsd}{0.7}
\pndef{e13/cifar100-20t/er/adaml23e-5/shared/jl}{80.8}
\pndef{e13/cifar100-20t/er/adaml23e-5/shared/jlsd}{0.6}
\pndef{e13/cifar100-20t/er/adaml23e-5/shared/n}{5}
\pndef{e13/cifar100-20t/er/adaml23e-5/shared/norm}{2.643}
\pndef{e13/cifar100-20t/er/adaml23e-5/shared/normlast}{1.232}
\pndef{e13/cifar100-20t/er/adaml23e-5/shared/normlastsd}{0.066}
\pndef{e13/cifar100-20t/er/adaml23e-5/shared/normsd}{0.036}
\pndef{e13/cifar100-20t/er/adaml23e-5/shared/probe}{81.8}
\pndef{e13/cifar100-20t/er/adaml23e-5/shared/probesd}{0.9}
\pndef{e13/cifar100-20t/er/adaml23e-5/shared/seeds}{74.0, 74.1, 76.8, 74.0, 74.2}
\pndef{e13/cifar100-20t/er/adaml25e-4/separate/acc}{65.1}
\pndef{e13/cifar100-20t/er/adaml25e-4/separate/accsd}{0.9}
\pndef{e13/cifar100-20t/er/adaml25e-4/separate/drop}{11.8}
\pndef{e13/cifar100-20t/er/adaml25e-4/separate/dropsd}{0.7}
\pndef{e13/cifar100-20t/er/adaml25e-4/separate/jl}{76.2}
\pndef{e13/cifar100-20t/er/adaml25e-4/separate/jlsd}{1.0}
\pndef{e13/cifar100-20t/er/adaml25e-4/separate/n}{5}
\pndef{e13/cifar100-20t/er/adaml25e-4/separate/norm}{1.728}
\pndef{e13/cifar100-20t/er/adaml25e-4/separate/normlast}{0.999}
\pndef{e13/cifar100-20t/er/adaml25e-4/separate/normlastsd}{0.051}
\pndef{e13/cifar100-20t/er/adaml25e-4/separate/normsd}{0.067}
\pndef{e13/cifar100-20t/er/adaml25e-4/separate/probe}{75.9}
\pndef{e13/cifar100-20t/er/adaml25e-4/separate/probesd}{0.8}
\pndef{e13/cifar100-20t/er/adaml25e-4/separate/seeds}{64.5, 64.8, 65.5, 64.1, 66.3}
\pndef{e13/cifar100-20t/er/adaml25e-4/shared/acc}{65.7}
\pndef{e13/cifar100-20t/er/adaml25e-4/shared/accsd}{1.2}
\pndef{e13/cifar100-20t/er/adaml25e-4/shared/drop}{11.4}
\pndef{e13/cifar100-20t/er/adaml25e-4/shared/dropsd}{1.1}
\pndef{e13/cifar100-20t/er/adaml25e-4/shared/jl}{76.5}
\pndef{e13/cifar100-20t/er/adaml25e-4/shared/jlsd}{1.1}
\pndef{e13/cifar100-20t/er/adaml25e-4/shared/n}{5}
\pndef{e13/cifar100-20t/er/adaml25e-4/shared/norm}{1.710}
\pndef{e13/cifar100-20t/er/adaml25e-4/shared/normlast}{1.002}
\pndef{e13/cifar100-20t/er/adaml25e-4/shared/normlastsd}{0.046}
\pndef{e13/cifar100-20t/er/adaml25e-4/shared/normsd}{0.096}
\pndef{e13/cifar100-20t/er/adaml25e-4/shared/probe}{76.2}
\pndef{e13/cifar100-20t/er/adaml25e-4/shared/probesd}{1.2}
\pndef{e13/cifar100-20t/er/adaml25e-4/shared/seeds}{65.0, 64.2, 67.3, 66.0, 65.9}
\pndef{e13/cifar100-20t/er/adaml2masked5e-4/separate/acc}{70.1}
\pndef{e13/cifar100-20t/er/adaml2masked5e-4/separate/accsd}{1.2}
\pndef{e13/cifar100-20t/er/adaml2masked5e-4/separate/drop}{12.0}
\pndef{e13/cifar100-20t/er/adaml2masked5e-4/separate/dropsd}{0.7}
\pndef{e13/cifar100-20t/er/adaml2masked5e-4/separate/jl}{81.5}
\pndef{e13/cifar100-20t/er/adaml2masked5e-4/separate/jlsd}{0.8}
\pndef{e13/cifar100-20t/er/adaml2masked5e-4/separate/n}{5}
\pndef{e13/cifar100-20t/er/adaml2masked5e-4/separate/norm}{2.015}
\pndef{e13/cifar100-20t/er/adaml2masked5e-4/separate/normlast}{1.143}
\pndef{e13/cifar100-20t/er/adaml2masked5e-4/separate/normlastsd}{0.041}
\pndef{e13/cifar100-20t/er/adaml2masked5e-4/separate/normsd}{0.078}
\pndef{e13/cifar100-20t/er/adaml2masked5e-4/separate/probe}{79.5}
\pndef{e13/cifar100-20t/er/adaml2masked5e-4/separate/probesd}{1.0}
\pndef{e13/cifar100-20t/er/adaml2masked5e-4/separate/seeds}{69.1, 70.0, 72.0, 69.1, 70.1}
\pndef{e13/cifar100-20t/er/adaml2masked5e-4/shared/acc}{70.5}
\pndef{e13/cifar100-20t/er/adaml2masked5e-4/shared/accsd}{1.2}
\pndef{e13/cifar100-20t/er/adaml2masked5e-4/shared/drop}{11.5}
\pndef{e13/cifar100-20t/er/adaml2masked5e-4/shared/dropsd}{0.6}
\pndef{e13/cifar100-20t/er/adaml2masked5e-4/shared/jl}{81.4}
\pndef{e13/cifar100-20t/er/adaml2masked5e-4/shared/jlsd}{0.8}
\pndef{e13/cifar100-20t/er/adaml2masked5e-4/shared/n}{5}
\pndef{e13/cifar100-20t/er/adaml2masked5e-4/shared/norm}{2.050}
\pndef{e13/cifar100-20t/er/adaml2masked5e-4/shared/normlast}{1.154}
\pndef{e13/cifar100-20t/er/adaml2masked5e-4/shared/normlastsd}{0.041}
\pndef{e13/cifar100-20t/er/adaml2masked5e-4/shared/normsd}{0.074}
\pndef{e13/cifar100-20t/er/adaml2masked5e-4/shared/probe}{79.6}
\pndef{e13/cifar100-20t/er/adaml2masked5e-4/shared/probesd}{0.8}
\pndef{e13/cifar100-20t/er/adaml2masked5e-4/shared/seeds}{70.5, 69.5, 72.5, 69.4, 70.5}
\pndef{e13/cifar100-20t/er/adamw0.05/separate/acc}{76.9}
\pndef{e13/cifar100-20t/er/adamw0.05/separate/accsd}{1.0}
\pndef{e13/cifar100-20t/er/adamw0.05/separate/drop}{5.6}
\pndef{e13/cifar100-20t/er/adamw0.05/separate/dropsd}{0.6}
\pndef{e13/cifar100-20t/er/adamw0.05/separate/jl}{82.2}
\pndef{e13/cifar100-20t/er/adamw0.05/separate/jlsd}{0.5}
\pndef{e13/cifar100-20t/er/adamw0.05/separate/n}{5}
\pndef{e13/cifar100-20t/er/adamw0.05/separate/norm}{2.601}
\pndef{e13/cifar100-20t/er/adamw0.05/separate/normlast}{1.226}
\pndef{e13/cifar100-20t/er/adamw0.05/separate/normlastsd}{0.022}
\pndef{e13/cifar100-20t/er/adamw0.05/separate/normsd}{0.035}
\pndef{e13/cifar100-20t/er/adamw0.05/separate/probe}{83.3}
\pndef{e13/cifar100-20t/er/adamw0.05/separate/probesd}{0.7}
\pndef{e13/cifar100-20t/er/adamw0.05/separate/seeds}{76.7, 77.0, 78.5, 76.2, 76.0}
\pndef{e13/cifar100-20t/er/adamw0.05/shared/acc}{77.3}
\pndef{e13/cifar100-20t/er/adamw0.05/shared/accsd}{0.8}
\pndef{e13/cifar100-20t/er/adamw0.05/shared/drop}{5.3}
\pndef{e13/cifar100-20t/er/adamw0.05/shared/dropsd}{0.7}
\pndef{e13/cifar100-20t/er/adamw0.05/shared/jl}{82.3}
\pndef{e13/cifar100-20t/er/adamw0.05/shared/jlsd}{0.7}
\pndef{e13/cifar100-20t/er/adamw0.05/shared/n}{10}
\pndef{e13/cifar100-20t/er/adamw0.05/shared/norm}{2.619}
\pndef{e13/cifar100-20t/er/adamw0.05/shared/normlast}{1.208}
\pndef{e13/cifar100-20t/er/adamw0.05/shared/normlastsd}{0.031}
\pndef{e13/cifar100-20t/er/adamw0.05/shared/normsd}{0.036}
\pndef{e13/cifar100-20t/er/adamw0.05/shared/probe}{83.3}
\pndef{e13/cifar100-20t/er/adamw0.05/shared/probesd}{0.7}
\pndef{e13/cifar100-20t/er/adamw0.05/shared/seeds}{76.9, 77.6, 78.6, 76.3, 77.1, 77.1, 77.1, 76.3, 76.9, 78.7}
\pndef{e13/cifar100-20t/er/adamw0.1/shared/acc}{77.2}
\pndef{e13/cifar100-20t/er/adamw0.1/shared/accsd}{1.1}
\pndef{e13/cifar100-20t/er/adamw0.1/shared/drop}{5.2}
\pndef{e13/cifar100-20t/er/adamw0.1/shared/dropsd}{0.6}
\pndef{e13/cifar100-20t/er/adamw0.1/shared/jl}{82.1}
\pndef{e13/cifar100-20t/er/adamw0.1/shared/jlsd}{0.5}
\pndef{e13/cifar100-20t/er/adamw0.1/shared/n}{5}
\pndef{e13/cifar100-20t/er/adamw0.1/shared/norm}{2.605}
\pndef{e13/cifar100-20t/er/adamw0.1/shared/normlast}{1.239}
\pndef{e13/cifar100-20t/er/adamw0.1/shared/normlastsd}{0.036}
\pndef{e13/cifar100-20t/er/adamw0.1/shared/normsd}{0.034}
\pndef{e13/cifar100-20t/er/adamw0.1/shared/probe}{83.3}
\pndef{e13/cifar100-20t/er/adamw0.1/shared/probesd}{0.5}
\pndef{e13/cifar100-20t/er/adamw0.1/shared/seeds}{76.8, 77.0, 79.1, 76.3, 76.6}
\pndef{e13/cifar100-20t/er/adamw1e-2/shared/acc}{76.7}
\pndef{e13/cifar100-20t/er/adamw1e-2/shared/accsd}{0.9}
\pndef{e13/cifar100-20t/er/adamw1e-2/shared/drop}{5.6}
\pndef{e13/cifar100-20t/er/adamw1e-2/shared/dropsd}{0.7}
\pndef{e13/cifar100-20t/er/adamw1e-2/shared/jl}{82.1}
\pndef{e13/cifar100-20t/er/adamw1e-2/shared/jlsd}{0.5}
\pndef{e13/cifar100-20t/er/adamw1e-2/shared/n}{5}
\pndef{e13/cifar100-20t/er/adamw1e-2/shared/norm}{2.616}
\pndef{e13/cifar100-20t/er/adamw1e-2/shared/normlast}{1.218}
\pndef{e13/cifar100-20t/er/adamw1e-2/shared/normlastsd}{0.025}
\pndef{e13/cifar100-20t/er/adamw1e-2/shared/normsd}{0.021}
\pndef{e13/cifar100-20t/er/adamw1e-2/shared/probe}{83.0}
\pndef{e13/cifar100-20t/er/adamw1e-2/shared/probesd}{0.7}
\pndef{e13/cifar100-20t/er/adamw1e-2/shared/seeds}{75.9, 76.0, 78.1, 76.7, 76.9}
\pndef{e13/cifar100-20t/er/adamw1e-3/shared/acc}{77.0}
\pndef{e13/cifar100-20t/er/adamw1e-3/shared/accsd}{0.7}
\pndef{e13/cifar100-20t/er/adamw1e-3/shared/drop}{5.4}
\pndef{e13/cifar100-20t/er/adamw1e-3/shared/dropsd}{0.4}
\pndef{e13/cifar100-20t/er/adamw1e-3/shared/jl}{82.2}
\pndef{e13/cifar100-20t/er/adamw1e-3/shared/jlsd}{0.7}
\pndef{e13/cifar100-20t/er/adamw1e-3/shared/n}{5}
\pndef{e13/cifar100-20t/er/adamw1e-3/shared/norm}{2.626}
\pndef{e13/cifar100-20t/er/adamw1e-3/shared/normlast}{1.225}
\pndef{e13/cifar100-20t/er/adamw1e-3/shared/normlastsd}{0.030}
\pndef{e13/cifar100-20t/er/adamw1e-3/shared/normsd}{0.045}
\pndef{e13/cifar100-20t/er/adamw1e-3/shared/probe}{83.0}
\pndef{e13/cifar100-20t/er/adamw1e-3/shared/probesd}{0.8}
\pndef{e13/cifar100-20t/er/adamw1e-3/shared/seeds}{77.1, 77.6, 77.9, 76.4, 76.3}
\pndef{e13/cifar100-20t/er/adamw1e-4/shared/acc}{77.1}
\pndef{e13/cifar100-20t/er/adamw1e-4/shared/accsd}{0.7}
\pndef{e13/cifar100-20t/er/adamw1e-4/shared/drop}{5.4}
\pndef{e13/cifar100-20t/er/adamw1e-4/shared/dropsd}{0.4}
\pndef{e13/cifar100-20t/er/adamw1e-4/shared/jl}{82.2}
\pndef{e13/cifar100-20t/er/adamw1e-4/shared/jlsd}{0.4}
\pndef{e13/cifar100-20t/er/adamw1e-4/shared/n}{5}
\pndef{e13/cifar100-20t/er/adamw1e-4/shared/norm}{2.628}
\pndef{e13/cifar100-20t/er/adamw1e-4/shared/normlast}{1.213}
\pndef{e13/cifar100-20t/er/adamw1e-4/shared/normlastsd}{0.030}
\pndef{e13/cifar100-20t/er/adamw1e-4/shared/normsd}{0.031}
\pndef{e13/cifar100-20t/er/adamw1e-4/shared/probe}{83.2}
\pndef{e13/cifar100-20t/er/adamw1e-4/shared/probesd}{0.5}
\pndef{e13/cifar100-20t/er/adamw1e-4/shared/seeds}{77.2, 76.8, 78.2, 76.6, 76.6}
\pndef{e13/cifar100-20t/er/sgd1e-4/separate/acc}{77.9}
\pndef{e13/cifar100-20t/er/sgd1e-4/separate/accsd}{0.2}
\pndef{e13/cifar100-20t/er/sgd1e-4/separate/drop}{2.6}
\pndef{e13/cifar100-20t/er/sgd1e-4/separate/dropsd}{0.3}
\pndef{e13/cifar100-20t/er/sgd1e-4/separate/jl}{80.4}
\pndef{e13/cifar100-20t/er/sgd1e-4/separate/jlsd}{0.4}
\pndef{e13/cifar100-20t/er/sgd1e-4/separate/n}{5}
\pndef{e13/cifar100-20t/er/sgd1e-4/separate/norm}{1.305}
\pndef{e13/cifar100-20t/er/sgd1e-4/separate/normlast}{1.010}
\pndef{e13/cifar100-20t/er/sgd1e-4/separate/normlastsd}{0.006}
\pndef{e13/cifar100-20t/er/sgd1e-4/separate/normsd}{0.006}
\pndef{e13/cifar100-20t/er/sgd1e-4/separate/probe}{82.3}
\pndef{e13/cifar100-20t/er/sgd1e-4/separate/probesd}{0.2}
\pndef{e13/cifar100-20t/er/sgd1e-4/separate/seeds}{78.0, 77.9, 78.0, 78.1, 77.7}
\pndef{e13/cifar100-20t/er/sgd1e-4/shared/acc}{78.3}
\pndef{e13/cifar100-20t/er/sgd1e-4/shared/accsd}{0.3}
\pndef{e13/cifar100-20t/er/sgd1e-4/shared/drop}{2.4}
\pndef{e13/cifar100-20t/er/sgd1e-4/shared/dropsd}{0.4}
\pndef{e13/cifar100-20t/er/sgd1e-4/shared/jl}{80.5}
\pndef{e13/cifar100-20t/er/sgd1e-4/shared/jlsd}{0.2}
\pndef{e13/cifar100-20t/er/sgd1e-4/shared/n}{5}
\pndef{e13/cifar100-20t/er/sgd1e-4/shared/norm}{1.302}
\pndef{e13/cifar100-20t/er/sgd1e-4/shared/normlast}{1.009}
\pndef{e13/cifar100-20t/er/sgd1e-4/shared/normlastsd}{0.007}
\pndef{e13/cifar100-20t/er/sgd1e-4/shared/normsd}{0.005}
\pndef{e13/cifar100-20t/er/sgd1e-4/shared/probe}{82.7}
\pndef{e13/cifar100-20t/er/sgd1e-4/shared/probesd}{0.1}
\pndef{e13/cifar100-20t/er/sgd1e-4/shared/seeds}{78.1, 78.1, 78.4, 78.8, 78.1}
\pndef{e13/cifar100-20t/ewcl10/adam0/shared/acc}{39.0}
\pndef{e13/cifar100-20t/ewcl10/adam0/shared/accsd}{2.2}
\pndef{e13/cifar100-20t/ewcl10/adam0/shared/drop}{49.1}
\pndef{e13/cifar100-20t/ewcl10/adam0/shared/dropsd}{2.1}
\pndef{e13/cifar100-20t/ewcl10/adam0/shared/jl}{85.6}
\pndef{e13/cifar100-20t/ewcl10/adam0/shared/jlsd}{0.3}
\pndef{e13/cifar100-20t/ewcl10/adam0/shared/n}{3}
\pndef{e13/cifar100-20t/ewcl10/adam0/shared/norm}{1.000}
\pndef{e13/cifar100-20t/ewcl10/adam0/shared/normlast}{1.000}
\pndef{e13/cifar100-20t/ewcl10/adam0/shared/normlastsd}{0.000}
\pndef{e13/cifar100-20t/ewcl10/adam0/shared/normsd}{0.000}
\pndef{e13/cifar100-20t/ewcl10/adam0/shared/probe}{79.6}
\pndef{e13/cifar100-20t/ewcl10/adam0/shared/probesd}{0.4}
\pndef{e13/cifar100-20t/ewcl10/adam0/shared/seeds}{39.1, 36.7, 41.2}
\pndef{e13/cifar100-20t/ewcl10/adaml21e-4/shared/acc}{37.3}
\pndef{e13/cifar100-20t/ewcl10/adaml21e-4/shared/accsd}{1.4}
\pndef{e13/cifar100-20t/ewcl10/adaml21e-4/shared/drop}{50.5}
\pndef{e13/cifar100-20t/ewcl10/adaml21e-4/shared/dropsd}{1.7}
\pndef{e13/cifar100-20t/ewcl10/adaml21e-4/shared/jl}{85.3}
\pndef{e13/cifar100-20t/ewcl10/adaml21e-4/shared/jlsd}{0.2}
\pndef{e13/cifar100-20t/ewcl10/adaml21e-4/shared/n}{3}
\pndef{e13/cifar100-20t/ewcl10/adaml21e-4/shared/norm}{0.986}
\pndef{e13/cifar100-20t/ewcl10/adaml21e-4/shared/normlast}{0.989}
\pndef{e13/cifar100-20t/ewcl10/adaml21e-4/shared/normlastsd}{0.002}
\pndef{e13/cifar100-20t/ewcl10/adaml21e-4/shared/normsd}{0.002}
\pndef{e13/cifar100-20t/ewcl10/adaml21e-4/shared/probe}{79.7}
\pndef{e13/cifar100-20t/ewcl10/adaml21e-4/shared/probesd}{0.3}
\pndef{e13/cifar100-20t/ewcl10/adaml21e-4/shared/seeds}{36.1, 38.9, 37.0}
\pndef{e13/cifar100-20t/ewcl10/adamw0.05/shared/acc}{38.0}
\pndef{e13/cifar100-20t/ewcl10/adamw0.05/shared/accsd}{3.4}
\pndef{e13/cifar100-20t/ewcl10/adamw0.05/shared/drop}{50.2}
\pndef{e13/cifar100-20t/ewcl10/adamw0.05/shared/dropsd}{3.4}
\pndef{e13/cifar100-20t/ewcl10/adamw0.05/shared/jl}{85.7}
\pndef{e13/cifar100-20t/ewcl10/adamw0.05/shared/jlsd}{0.3}
\pndef{e13/cifar100-20t/ewcl10/adamw0.05/shared/n}{3}
\pndef{e13/cifar100-20t/ewcl10/adamw0.05/shared/norm}{1.000}
\pndef{e13/cifar100-20t/ewcl10/adamw0.05/shared/normlast}{1.000}
\pndef{e13/cifar100-20t/ewcl10/adamw0.05/shared/normlastsd}{0.000}
\pndef{e13/cifar100-20t/ewcl10/adamw0.05/shared/normsd}{0.000}
\pndef{e13/cifar100-20t/ewcl10/adamw0.05/shared/probe}{79.5}
\pndef{e13/cifar100-20t/ewcl10/adamw0.05/shared/probesd}{0.3}
\pndef{e13/cifar100-20t/ewcl10/adamw0.05/shared/seeds}{34.1, 39.6, 40.4}
\pndef{e13/cifar100-20t/ewcl100/adam0/shared/acc}{64.3}
\pndef{e13/cifar100-20t/ewcl100/adam0/shared/accsd}{0.9}
\pndef{e13/cifar100-20t/ewcl100/adam0/shared/drop}{18.8}
\pndef{e13/cifar100-20t/ewcl100/adam0/shared/dropsd}{0.9}
\pndef{e13/cifar100-20t/ewcl100/adam0/shared/jl}{82.1}
\pndef{e13/cifar100-20t/ewcl100/adam0/shared/jlsd}{0.1}
\pndef{e13/cifar100-20t/ewcl100/adam0/shared/n}{5}
\pndef{e13/cifar100-20t/ewcl100/adam0/shared/norm}{1.000}
\pndef{e13/cifar100-20t/ewcl100/adam0/shared/normlast}{1.000}
\pndef{e13/cifar100-20t/ewcl100/adam0/shared/normlastsd}{0.000}
\pndef{e13/cifar100-20t/ewcl100/adam0/shared/normsd}{0.000}
\pndef{e13/cifar100-20t/ewcl100/adam0/shared/probe}{78.1}
\pndef{e13/cifar100-20t/ewcl100/adam0/shared/probesd}{0.6}
\pndef{e13/cifar100-20t/ewcl100/adam0/shared/seeds}{63.3, 63.5, 65.0, 64.2, 65.2}
\pndef{e13/cifar100-20t/ewcl100/adaml21e-4/shared/acc}{59.4}
\pndef{e13/cifar100-20t/ewcl100/adaml21e-4/shared/accsd}{1.2}
\pndef{e13/cifar100-20t/ewcl100/adaml21e-4/shared/drop}{23.4}
\pndef{e13/cifar100-20t/ewcl100/adaml21e-4/shared/dropsd}{1.2}
\pndef{e13/cifar100-20t/ewcl100/adaml21e-4/shared/jl}{81.6}
\pndef{e13/cifar100-20t/ewcl100/adaml21e-4/shared/jlsd}{0.2}
\pndef{e13/cifar100-20t/ewcl100/adaml21e-4/shared/n}{5}
\pndef{e13/cifar100-20t/ewcl100/adaml21e-4/shared/norm}{1.000}
\pndef{e13/cifar100-20t/ewcl100/adaml21e-4/shared/normlast}{1.000}
\pndef{e13/cifar100-20t/ewcl100/adaml21e-4/shared/normlastsd}{0.000}
\pndef{e13/cifar100-20t/ewcl100/adaml21e-4/shared/normsd}{0.000}
\pndef{e13/cifar100-20t/ewcl100/adaml21e-4/shared/probe}{78.6}
\pndef{e13/cifar100-20t/ewcl100/adaml21e-4/shared/probesd}{0.3}
\pndef{e13/cifar100-20t/ewcl100/adaml21e-4/shared/seeds}{60.1, 60.9, 58.2, 58.1, 59.6}
\pndef{e13/cifar100-20t/ewcl100/adaml25e-4/shared/acc}{56.4}
\pndef{e13/cifar100-20t/ewcl100/adaml25e-4/shared/accsd}{1.2}
\pndef{e13/cifar100-20t/ewcl100/adaml25e-4/shared/drop}{25.1}
\pndef{e13/cifar100-20t/ewcl100/adaml25e-4/shared/dropsd}{1.4}
\pndef{e13/cifar100-20t/ewcl100/adaml25e-4/shared/jl}{80.3}
\pndef{e13/cifar100-20t/ewcl100/adaml25e-4/shared/jlsd}{0.4}
\pndef{e13/cifar100-20t/ewcl100/adaml25e-4/shared/n}{5}
\pndef{e13/cifar100-20t/ewcl100/adaml25e-4/shared/norm}{0.996}
\pndef{e13/cifar100-20t/ewcl100/adaml25e-4/shared/normlast}{0.996}
\pndef{e13/cifar100-20t/ewcl100/adaml25e-4/shared/normlastsd}{0.001}
\pndef{e13/cifar100-20t/ewcl100/adaml25e-4/shared/normsd}{0.001}
\pndef{e13/cifar100-20t/ewcl100/adaml25e-4/shared/probe}{78.2}
\pndef{e13/cifar100-20t/ewcl100/adaml25e-4/shared/probesd}{0.4}
\pndef{e13/cifar100-20t/ewcl100/adaml25e-4/shared/seeds}{58.0, 55.4, 55.2, 56.9, 56.5}
\pndef{e13/cifar100-20t/ewcl100/adamw0.05/shared/acc}{64.8}
\pndef{e13/cifar100-20t/ewcl100/adamw0.05/shared/accsd}{0.4}
\pndef{e13/cifar100-20t/ewcl100/adamw0.05/shared/drop}{18.3}
\pndef{e13/cifar100-20t/ewcl100/adamw0.05/shared/dropsd}{0.4}
\pndef{e13/cifar100-20t/ewcl100/adamw0.05/shared/jl}{82.1}
\pndef{e13/cifar100-20t/ewcl100/adamw0.05/shared/jlsd}{0.2}
\pndef{e13/cifar100-20t/ewcl100/adamw0.05/shared/n}{5}
\pndef{e13/cifar100-20t/ewcl100/adamw0.05/shared/norm}{1.000}
\pndef{e13/cifar100-20t/ewcl100/adamw0.05/shared/normlast}{1.000}
\pndef{e13/cifar100-20t/ewcl100/adamw0.05/shared/normlastsd}{0.000}
\pndef{e13/cifar100-20t/ewcl100/adamw0.05/shared/normsd}{0.000}
\pndef{e13/cifar100-20t/ewcl100/adamw0.05/shared/probe}{78.5}
\pndef{e13/cifar100-20t/ewcl100/adamw0.05/shared/probesd}{0.4}
\pndef{e13/cifar100-20t/ewcl100/adamw0.05/shared/seeds}{64.8, 64.3, 65.3, 64.9, 64.6}
\pndef{e13/cifar100-20t/ewcl100/sgd1e-4/shared/acc}{60.5}
\pndef{e13/cifar100-20t/ewcl100/sgd1e-4/shared/accsd}{1.2}
\pndef{e13/cifar100-20t/ewcl100/sgd1e-4/shared/drop}{13.8}
\pndef{e13/cifar100-20t/ewcl100/sgd1e-4/shared/dropsd}{0.9}
\pndef{e13/cifar100-20t/ewcl100/sgd1e-4/shared/jl}{73.5}
\pndef{e13/cifar100-20t/ewcl100/sgd1e-4/shared/jlsd}{0.9}
\pndef{e13/cifar100-20t/ewcl100/sgd1e-4/shared/n}{5}
\pndef{e13/cifar100-20t/ewcl100/sgd1e-4/shared/norm}{1.000}
\pndef{e13/cifar100-20t/ewcl100/sgd1e-4/shared/normlast}{1.000}
\pndef{e13/cifar100-20t/ewcl100/sgd1e-4/shared/normlastsd}{0.000}
\pndef{e13/cifar100-20t/ewcl100/sgd1e-4/shared/normsd}{0.000}
\pndef{e13/cifar100-20t/ewcl100/sgd1e-4/shared/probe}{67.4}
\pndef{e13/cifar100-20t/ewcl100/sgd1e-4/shared/probesd}{0.7}
\pndef{e13/cifar100-20t/ewcl100/sgd1e-4/shared/seeds}{60.9, 60.9, 61.9, 58.9, 59.7}
\pndef{e13/cifar100-20t/ewcl1000/adam0/shared/acc}{66.8}
\pndef{e13/cifar100-20t/ewcl1000/adam0/shared/accsd}{0.5}
\pndef{e13/cifar100-20t/ewcl1000/adam0/shared/drop}{9.5}
\pndef{e13/cifar100-20t/ewcl1000/adam0/shared/dropsd}{0.8}
\pndef{e13/cifar100-20t/ewcl1000/adam0/shared/jl}{75.8}
\pndef{e13/cifar100-20t/ewcl1000/adam0/shared/jlsd}{0.3}
\pndef{e13/cifar100-20t/ewcl1000/adam0/shared/n}{3}
\pndef{e13/cifar100-20t/ewcl1000/adam0/shared/norm}{1.000}
\pndef{e13/cifar100-20t/ewcl1000/adam0/shared/normlast}{1.000}
\pndef{e13/cifar100-20t/ewcl1000/adam0/shared/normlastsd}{0.000}
\pndef{e13/cifar100-20t/ewcl1000/adam0/shared/normsd}{0.000}
\pndef{e13/cifar100-20t/ewcl1000/adam0/shared/probe}{74.1}
\pndef{e13/cifar100-20t/ewcl1000/adam0/shared/probesd}{0.7}
\pndef{e13/cifar100-20t/ewcl1000/adam0/shared/seeds}{66.2, 67.2, 67.0}
\pndef{e13/cifar100-20t/ewcl1000/adaml21e-4/shared/acc}{66.8}
\pndef{e13/cifar100-20t/ewcl1000/adaml21e-4/shared/accsd}{0.1}
\pndef{e13/cifar100-20t/ewcl1000/adaml21e-4/shared/drop}{9.3}
\pndef{e13/cifar100-20t/ewcl1000/adaml21e-4/shared/dropsd}{0.4}
\pndef{e13/cifar100-20t/ewcl1000/adaml21e-4/shared/jl}{75.7}
\pndef{e13/cifar100-20t/ewcl1000/adaml21e-4/shared/jlsd}{0.3}
\pndef{e13/cifar100-20t/ewcl1000/adaml21e-4/shared/n}{3}
\pndef{e13/cifar100-20t/ewcl1000/adaml21e-4/shared/norm}{1.000}
\pndef{e13/cifar100-20t/ewcl1000/adaml21e-4/shared/normlast}{1.000}
\pndef{e13/cifar100-20t/ewcl1000/adaml21e-4/shared/normlastsd}{0.000}
\pndef{e13/cifar100-20t/ewcl1000/adaml21e-4/shared/normsd}{0.000}
\pndef{e13/cifar100-20t/ewcl1000/adaml21e-4/shared/probe}{74.6}
\pndef{e13/cifar100-20t/ewcl1000/adaml21e-4/shared/probesd}{0.2}
\pndef{e13/cifar100-20t/ewcl1000/adaml21e-4/shared/seeds}{66.8, 66.9, 66.8}
\pndef{e13/cifar100-20t/ewcl1000/adamw0.05/shared/acc}{67.2}
\pndef{e13/cifar100-20t/ewcl1000/adamw0.05/shared/accsd}{0.4}
\pndef{e13/cifar100-20t/ewcl1000/adamw0.05/shared/drop}{8.9}
\pndef{e13/cifar100-20t/ewcl1000/adamw0.05/shared/dropsd}{0.7}
\pndef{e13/cifar100-20t/ewcl1000/adamw0.05/shared/jl}{75.7}
\pndef{e13/cifar100-20t/ewcl1000/adamw0.05/shared/jlsd}{0.2}
\pndef{e13/cifar100-20t/ewcl1000/adamw0.05/shared/n}{3}
\pndef{e13/cifar100-20t/ewcl1000/adamw0.05/shared/norm}{1.000}
\pndef{e13/cifar100-20t/ewcl1000/adamw0.05/shared/normlast}{1.000}
\pndef{e13/cifar100-20t/ewcl1000/adamw0.05/shared/normlastsd}{0.000}
\pndef{e13/cifar100-20t/ewcl1000/adamw0.05/shared/normsd}{0.000}
\pndef{e13/cifar100-20t/ewcl1000/adamw0.05/shared/probe}{74.0}
\pndef{e13/cifar100-20t/ewcl1000/adamw0.05/shared/probesd}{0.4}
\pndef{e13/cifar100-20t/ewcl1000/adamw0.05/shared/seeds}{66.9, 67.2, 67.7}
\pndef{e13/cifar100-20t/ewcl30/adam0/shared/acc}{54.3}
\pndef{e13/cifar100-20t/ewcl30/adam0/shared/accsd}{0.8}
\pndef{e13/cifar100-20t/ewcl30/adam0/shared/drop}{31.5}
\pndef{e13/cifar100-20t/ewcl30/adam0/shared/dropsd}{0.8}
\pndef{e13/cifar100-20t/ewcl30/adam0/shared/jl}{84.2}
\pndef{e13/cifar100-20t/ewcl30/adam0/shared/jlsd}{0.1}
\pndef{e13/cifar100-20t/ewcl30/adam0/shared/n}{3}
\pndef{e13/cifar100-20t/ewcl30/adam0/shared/norm}{1.000}
\pndef{e13/cifar100-20t/ewcl30/adam0/shared/normlast}{1.000}
\pndef{e13/cifar100-20t/ewcl30/adam0/shared/normlastsd}{0.000}
\pndef{e13/cifar100-20t/ewcl30/adam0/shared/normsd}{0.000}
\pndef{e13/cifar100-20t/ewcl30/adam0/shared/probe}{80.0}
\pndef{e13/cifar100-20t/ewcl30/adam0/shared/probesd}{0.4}
\pndef{e13/cifar100-20t/ewcl30/adam0/shared/seeds}{53.7, 54.0, 55.2}
\pndef{e13/cifar100-20t/ewcl30/adaml21e-4/shared/acc}{48.9}
\pndef{e13/cifar100-20t/ewcl30/adaml21e-4/shared/accsd}{1.9}
\pndef{e13/cifar100-20t/ewcl30/adaml21e-4/shared/drop}{36.9}
\pndef{e13/cifar100-20t/ewcl30/adaml21e-4/shared/dropsd}{2.2}
\pndef{e13/cifar100-20t/ewcl30/adaml21e-4/shared/jl}{83.9}
\pndef{e13/cifar100-20t/ewcl30/adaml21e-4/shared/jlsd}{0.2}
\pndef{e13/cifar100-20t/ewcl30/adaml21e-4/shared/n}{3}
\pndef{e13/cifar100-20t/ewcl30/adaml21e-4/shared/norm}{0.997}
\pndef{e13/cifar100-20t/ewcl30/adaml21e-4/shared/normlast}{0.997}
\pndef{e13/cifar100-20t/ewcl30/adaml21e-4/shared/normlastsd}{0.001}
\pndef{e13/cifar100-20t/ewcl30/adaml21e-4/shared/normsd}{0.000}
\pndef{e13/cifar100-20t/ewcl30/adaml21e-4/shared/probe}{79.6}
\pndef{e13/cifar100-20t/ewcl30/adaml21e-4/shared/probesd}{0.5}
\pndef{e13/cifar100-20t/ewcl30/adaml21e-4/shared/seeds}{46.8, 50.6, 49.2}
\pndef{e13/cifar100-20t/ewcl30/adamw0.05/shared/acc}{52.8}
\pndef{e13/cifar100-20t/ewcl30/adamw0.05/shared/accsd}{2.2}
\pndef{e13/cifar100-20t/ewcl30/adamw0.05/shared/drop}{33.1}
\pndef{e13/cifar100-20t/ewcl30/adamw0.05/shared/dropsd}{2.4}
\pndef{e13/cifar100-20t/ewcl30/adamw0.05/shared/jl}{84.2}
\pndef{e13/cifar100-20t/ewcl30/adamw0.05/shared/jlsd}{0.3}
\pndef{e13/cifar100-20t/ewcl30/adamw0.05/shared/n}{3}
\pndef{e13/cifar100-20t/ewcl30/adamw0.05/shared/norm}{1.000}
\pndef{e13/cifar100-20t/ewcl30/adamw0.05/shared/normlast}{1.000}
\pndef{e13/cifar100-20t/ewcl30/adamw0.05/shared/normlastsd}{0.000}
\pndef{e13/cifar100-20t/ewcl30/adamw0.05/shared/normsd}{0.000}
\pndef{e13/cifar100-20t/ewcl30/adamw0.05/shared/probe}{79.9}
\pndef{e13/cifar100-20t/ewcl30/adamw0.05/shared/probesd}{0.4}
\pndef{e13/cifar100-20t/ewcl30/adamw0.05/shared/seeds}{50.4, 53.1, 54.7}
\pndef{e13/cifar100-20t/lwf/adam0/separate/acc}{70.9}
\pndef{e13/cifar100-20t/lwf/adam0/separate/accsd}{1.4}
\pndef{e13/cifar100-20t/lwf/adam0/separate/drop}{17.3}
\pndef{e13/cifar100-20t/lwf/adam0/separate/dropsd}{1.4}
\pndef{e13/cifar100-20t/lwf/adam0/separate/jl}{87.3}
\pndef{e13/cifar100-20t/lwf/adam0/separate/jlsd}{0.2}
\pndef{e13/cifar100-20t/lwf/adam0/separate/n}{5}
\pndef{e13/cifar100-20t/lwf/adam0/separate/norm}{1.142}
\pndef{e13/cifar100-20t/lwf/adam0/separate/normlast}{1.123}
\pndef{e13/cifar100-20t/lwf/adam0/separate/normlastsd}{0.017}
\pndef{e13/cifar100-20t/lwf/adam0/separate/normsd}{0.007}
\pndef{e13/cifar100-20t/lwf/adam0/separate/probe}{85.2}
\pndef{e13/cifar100-20t/lwf/adam0/separate/probesd}{0.3}
\pndef{e13/cifar100-20t/lwf/adam0/separate/seeds}{71.6, 68.9, 72.4, 70.0, 71.5}
\pndef{e13/cifar100-20t/lwf/adam0/shared/acc}{71.7}
\pndef{e13/cifar100-20t/lwf/adam0/shared/accsd}{1.7}
\pndef{e13/cifar100-20t/lwf/adam0/shared/drop}{16.5}
\pndef{e13/cifar100-20t/lwf/adam0/shared/dropsd}{1.8}
\pndef{e13/cifar100-20t/lwf/adam0/shared/jl}{87.3}
\pndef{e13/cifar100-20t/lwf/adam0/shared/jlsd}{0.3}
\pndef{e13/cifar100-20t/lwf/adam0/shared/n}{10}
\pndef{e13/cifar100-20t/lwf/adam0/shared/norm}{1.144}
\pndef{e13/cifar100-20t/lwf/adam0/shared/normlast}{1.132}
\pndef{e13/cifar100-20t/lwf/adam0/shared/normlastsd}{0.019}
\pndef{e13/cifar100-20t/lwf/adam0/shared/normsd}{0.009}
\pndef{e13/cifar100-20t/lwf/adam0/shared/probe}{85.3}
\pndef{e13/cifar100-20t/lwf/adam0/shared/probesd}{0.4}
\pndef{e13/cifar100-20t/lwf/adam0/shared/seeds}{72.1, 70.1, 72.0, 69.8, 71.2, 70.7, 74.2, 69.6, 72.8, 74.2}
\pndef{e13/cifar100-20t/lwf/adam0/shared_reinit/acc}{70.9}
\pndef{e13/cifar100-20t/lwf/adam0/shared_reinit/accsd}{1.4}
\pndef{e13/cifar100-20t/lwf/adam0/shared_reinit/drop}{17.3}
\pndef{e13/cifar100-20t/lwf/adam0/shared_reinit/dropsd}{1.6}
\pndef{e13/cifar100-20t/lwf/adam0/shared_reinit/jl}{87.4}
\pndef{e13/cifar100-20t/lwf/adam0/shared_reinit/jlsd}{0.4}
\pndef{e13/cifar100-20t/lwf/adam0/shared_reinit/n}{5}
\pndef{e13/cifar100-20t/lwf/adam0/shared_reinit/norm}{1.135}
\pndef{e13/cifar100-20t/lwf/adam0/shared_reinit/normlast}{1.123}
\pndef{e13/cifar100-20t/lwf/adam0/shared_reinit/normlastsd}{0.033}
\pndef{e13/cifar100-20t/lwf/adam0/shared_reinit/normsd}{0.011}
\pndef{e13/cifar100-20t/lwf/adam0/shared_reinit/probe}{85.1}
\pndef{e13/cifar100-20t/lwf/adam0/shared_reinit/probesd}{0.5}
\pndef{e13/cifar100-20t/lwf/adam0/shared_reinit/seeds}{72.7, 70.5, 71.4, 68.8, 71.2}
\pndef{e13/cifar100-20t/lwf/adaml21e-3/shared/acc}{25.0}
\pndef{e13/cifar100-20t/lwf/adaml21e-3/shared/accsd}{0.7}
\pndef{e13/cifar100-20t/lwf/adaml21e-3/shared/drop}{61.7}
\pndef{e13/cifar100-20t/lwf/adaml21e-3/shared/dropsd}{1.0}
\pndef{e13/cifar100-20t/lwf/adaml21e-3/shared/jl}{83.6}
\pndef{e13/cifar100-20t/lwf/adaml21e-3/shared/jlsd}{1.6}
\pndef{e13/cifar100-20t/lwf/adaml21e-3/shared/n}{5}
\pndef{e13/cifar100-20t/lwf/adaml21e-3/shared/norm}{0.188}
\pndef{e13/cifar100-20t/lwf/adaml21e-3/shared/normlast}{0.591}
\pndef{e13/cifar100-20t/lwf/adaml21e-3/shared/normlastsd}{0.067}
\pndef{e13/cifar100-20t/lwf/adaml21e-3/shared/normsd}{0.016}
\pndef{e13/cifar100-20t/lwf/adaml21e-3/shared/probe}{61.9}
\pndef{e13/cifar100-20t/lwf/adaml21e-3/shared/probesd}{2.7}
\pndef{e13/cifar100-20t/lwf/adaml21e-3/shared/seeds}{25.1, 24.4, 26.1, 24.6, 24.6}
\pndef{e13/cifar100-20t/lwf/adaml21e-4/separate/acc}{54.2}
\pndef{e13/cifar100-20t/lwf/adaml21e-4/separate/accsd}{3.7}
\pndef{e13/cifar100-20t/lwf/adaml21e-4/separate/drop}{35.2}
\pndef{e13/cifar100-20t/lwf/adaml21e-4/separate/dropsd}{3.8}
\pndef{e13/cifar100-20t/lwf/adaml21e-4/separate/jl}{87.7}
\pndef{e13/cifar100-20t/lwf/adaml21e-4/separate/jlsd}{0.4}
\pndef{e13/cifar100-20t/lwf/adaml21e-4/separate/n}{5}
\pndef{e13/cifar100-20t/lwf/adaml21e-4/separate/norm}{1.186}
\pndef{e13/cifar100-20t/lwf/adaml21e-4/separate/normlast}{1.111}
\pndef{e13/cifar100-20t/lwf/adaml21e-4/separate/normlastsd}{0.049}
\pndef{e13/cifar100-20t/lwf/adaml21e-4/separate/normsd}{0.060}
\pndef{e13/cifar100-20t/lwf/adaml21e-4/separate/probe}{81.8}
\pndef{e13/cifar100-20t/lwf/adaml21e-4/separate/probesd}{0.9}
\pndef{e13/cifar100-20t/lwf/adaml21e-4/separate/seeds}{55.4, 49.9, 59.4, 51.4, 55.0}
\pndef{e13/cifar100-20t/lwf/adaml21e-4/shared/acc}{54.8}
\pndef{e13/cifar100-20t/lwf/adaml21e-4/shared/accsd}{3.9}
\pndef{e13/cifar100-20t/lwf/adaml21e-4/shared/drop}{34.7}
\pndef{e13/cifar100-20t/lwf/adaml21e-4/shared/dropsd}{3.8}
\pndef{e13/cifar100-20t/lwf/adaml21e-4/shared/jl}{87.8}
\pndef{e13/cifar100-20t/lwf/adaml21e-4/shared/jlsd}{0.4}
\pndef{e13/cifar100-20t/lwf/adaml21e-4/shared/n}{10}
\pndef{e13/cifar100-20t/lwf/adaml21e-4/shared/norm}{1.191}
\pndef{e13/cifar100-20t/lwf/adaml21e-4/shared/normlast}{1.132}
\pndef{e13/cifar100-20t/lwf/adaml21e-4/shared/normlastsd}{0.039}
\pndef{e13/cifar100-20t/lwf/adaml21e-4/shared/normsd}{0.060}
\pndef{e13/cifar100-20t/lwf/adaml21e-4/shared/probe}{82.0}
\pndef{e13/cifar100-20t/lwf/adaml21e-4/shared/probesd}{1.2}
\pndef{e13/cifar100-20t/lwf/adaml21e-4/shared/seeds}{56.0, 51.7, 58.1, 48.9, 55.6, 56.5, 57.0, 47.9, 57.6, 59.1}
\pndef{e13/cifar100-20t/lwf/adaml21e-4/shared_reinit/acc}{64.4}
\pndef{e13/cifar100-20t/lwf/adaml21e-4/shared_reinit/accsd}{3.0}
\pndef{e13/cifar100-20t/lwf/adaml21e-4/shared_reinit/drop}{24.9}
\pndef{e13/cifar100-20t/lwf/adaml21e-4/shared_reinit/dropsd}{2.9}
\pndef{e13/cifar100-20t/lwf/adaml21e-4/shared_reinit/jl}{88.0}
\pndef{e13/cifar100-20t/lwf/adaml21e-4/shared_reinit/jlsd}{0.3}
\pndef{e13/cifar100-20t/lwf/adaml21e-4/shared_reinit/n}{5}
\pndef{e13/cifar100-20t/lwf/adaml21e-4/shared_reinit/norm}{1.459}
\pndef{e13/cifar100-20t/lwf/adaml21e-4/shared_reinit/normlast}{1.260}
\pndef{e13/cifar100-20t/lwf/adaml21e-4/shared_reinit/normlastsd}{0.041}
\pndef{e13/cifar100-20t/lwf/adaml21e-4/shared_reinit/normsd}{0.025}
\pndef{e13/cifar100-20t/lwf/adaml21e-4/shared_reinit/probe}{83.9}
\pndef{e13/cifar100-20t/lwf/adaml21e-4/shared_reinit/probesd}{0.8}
\pndef{e13/cifar100-20t/lwf/adaml21e-4/shared_reinit/seeds}{68.3, 63.6, 66.3, 60.4, 63.3}
\pndef{e13/cifar100-20t/lwf/adaml21e-5/shared/acc}{64.0}
\pndef{e13/cifar100-20t/lwf/adaml21e-5/shared/accsd}{0.5}
\pndef{e13/cifar100-20t/lwf/adaml21e-5/shared/drop}{24.3}
\pndef{e13/cifar100-20t/lwf/adaml21e-5/shared/dropsd}{0.7}
\pndef{e13/cifar100-20t/lwf/adaml21e-5/shared/jl}{87.1}
\pndef{e13/cifar100-20t/lwf/adaml21e-5/shared/jlsd}{0.4}
\pndef{e13/cifar100-20t/lwf/adaml21e-5/shared/n}{5}
\pndef{e13/cifar100-20t/lwf/adaml21e-5/shared/norm}{1.128}
\pndef{e13/cifar100-20t/lwf/adaml21e-5/shared/normlast}{1.199}
\pndef{e13/cifar100-20t/lwf/adaml21e-5/shared/normlastsd}{0.028}
\pndef{e13/cifar100-20t/lwf/adaml21e-5/shared/normsd}{0.013}
\pndef{e13/cifar100-20t/lwf/adaml21e-5/shared/probe}{84.3}
\pndef{e13/cifar100-20t/lwf/adaml21e-5/shared/probesd}{0.6}
\pndef{e13/cifar100-20t/lwf/adaml21e-5/shared/seeds}{64.3, 63.4, 64.8, 63.7, 63.9}
\pndef{e13/cifar100-20t/lwf/adaml23e-5/shared/acc}{61.1}
\pndef{e13/cifar100-20t/lwf/adaml23e-5/shared/accsd}{3.2}
\pndef{e13/cifar100-20t/lwf/adaml23e-5/shared/drop}{27.6}
\pndef{e13/cifar100-20t/lwf/adaml23e-5/shared/dropsd}{3.2}
\pndef{e13/cifar100-20t/lwf/adaml23e-5/shared/jl}{87.3}
\pndef{e13/cifar100-20t/lwf/adaml23e-5/shared/jlsd}{0.4}
\pndef{e13/cifar100-20t/lwf/adaml23e-5/shared/n}{5}
\pndef{e13/cifar100-20t/lwf/adaml23e-5/shared/norm}{1.208}
\pndef{e13/cifar100-20t/lwf/adaml23e-5/shared/normlast}{1.231}
\pndef{e13/cifar100-20t/lwf/adaml23e-5/shared/normlastsd}{0.027}
\pndef{e13/cifar100-20t/lwf/adaml23e-5/shared/normsd}{0.018}
\pndef{e13/cifar100-20t/lwf/adaml23e-5/shared/probe}{83.4}
\pndef{e13/cifar100-20t/lwf/adaml23e-5/shared/probesd}{1.0}
\pndef{e13/cifar100-20t/lwf/adaml23e-5/shared/seeds}{63.8, 57.9, 64.3, 57.7, 61.9}
\pndef{e13/cifar100-20t/lwf/adaml25e-4/separate/acc}{27.0}
\pndef{e13/cifar100-20t/lwf/adaml25e-4/separate/accsd}{3.6}
\pndef{e13/cifar100-20t/lwf/adaml25e-4/separate/drop}{62.0}
\pndef{e13/cifar100-20t/lwf/adaml25e-4/separate/dropsd}{2.9}
\pndef{e13/cifar100-20t/lwf/adaml25e-4/separate/jl}{85.9}
\pndef{e13/cifar100-20t/lwf/adaml25e-4/separate/jlsd}{1.0}
\pndef{e13/cifar100-20t/lwf/adaml25e-4/separate/n}{5}
\pndef{e13/cifar100-20t/lwf/adaml25e-4/separate/norm}{0.318}
\pndef{e13/cifar100-20t/lwf/adaml25e-4/separate/normlast}{0.719}
\pndef{e13/cifar100-20t/lwf/adaml25e-4/separate/normlastsd}{0.076}
\pndef{e13/cifar100-20t/lwf/adaml25e-4/separate/normsd}{0.125}
\pndef{e13/cifar100-20t/lwf/adaml25e-4/separate/probe}{67.8}
\pndef{e13/cifar100-20t/lwf/adaml25e-4/separate/probesd}{3.5}
\pndef{e13/cifar100-20t/lwf/adaml25e-4/separate/seeds}{25.2, 25.0, 33.3, 24.7, 26.5}
\pndef{e13/cifar100-20t/lwf/adaml25e-4/shared/acc}{28.1}
\pndef{e13/cifar100-20t/lwf/adaml25e-4/shared/accsd}{3.6}
\pndef{e13/cifar100-20t/lwf/adaml25e-4/shared/drop}{61.2}
\pndef{e13/cifar100-20t/lwf/adaml25e-4/shared/dropsd}{3.0}
\pndef{e13/cifar100-20t/lwf/adaml25e-4/shared/jl}{86.2}
\pndef{e13/cifar100-20t/lwf/adaml25e-4/shared/jlsd}{1.1}
\pndef{e13/cifar100-20t/lwf/adaml25e-4/shared/n}{5}
\pndef{e13/cifar100-20t/lwf/adaml25e-4/shared/norm}{0.358}
\pndef{e13/cifar100-20t/lwf/adaml25e-4/shared/normlast}{0.729}
\pndef{e13/cifar100-20t/lwf/adaml25e-4/shared/normlastsd}{0.073}
\pndef{e13/cifar100-20t/lwf/adaml25e-4/shared/normsd}{0.134}
\pndef{e13/cifar100-20t/lwf/adaml25e-4/shared/probe}{68.0}
\pndef{e13/cifar100-20t/lwf/adaml25e-4/shared/probesd}{4.1}
\pndef{e13/cifar100-20t/lwf/adaml25e-4/shared/seeds}{29.0, 25.0, 33.9, 25.2, 27.4}
\pndef{e13/cifar100-20t/lwf/adaml25e-4/shared_reinit/acc}{35.2}
\pndef{e13/cifar100-20t/lwf/adaml25e-4/shared_reinit/accsd}{6.4}
\pndef{e13/cifar100-20t/lwf/adaml25e-4/shared_reinit/drop}{54.8}
\pndef{e13/cifar100-20t/lwf/adaml25e-4/shared_reinit/dropsd}{6.0}
\pndef{e13/cifar100-20t/lwf/adaml25e-4/shared_reinit/jl}{87.2}
\pndef{e13/cifar100-20t/lwf/adaml25e-4/shared_reinit/jlsd}{0.8}
\pndef{e13/cifar100-20t/lwf/adaml25e-4/shared_reinit/n}{5}
\pndef{e13/cifar100-20t/lwf/adaml25e-4/shared_reinit/norm}{0.596}
\pndef{e13/cifar100-20t/lwf/adaml25e-4/shared_reinit/normlast}{0.949}
\pndef{e13/cifar100-20t/lwf/adaml25e-4/shared_reinit/normlastsd}{0.082}
\pndef{e13/cifar100-20t/lwf/adaml25e-4/shared_reinit/normsd}{0.173}
\pndef{e13/cifar100-20t/lwf/adaml25e-4/shared_reinit/probe}{75.3}
\pndef{e13/cifar100-20t/lwf/adaml25e-4/shared_reinit/probesd}{3.1}
\pndef{e13/cifar100-20t/lwf/adaml25e-4/shared_reinit/seeds}{42.6, 30.9, 41.2, 28.4, 32.8}
\pndef{e13/cifar100-20t/lwf/adamw0.05/shared/acc}{70.7}
\pndef{e13/cifar100-20t/lwf/adamw0.05/shared/accsd}{1.7}
\pndef{e13/cifar100-20t/lwf/adamw0.05/shared/drop}{17.6}
\pndef{e13/cifar100-20t/lwf/adamw0.05/shared/dropsd}{1.6}
\pndef{e13/cifar100-20t/lwf/adamw0.05/shared/jl}{87.5}
\pndef{e13/cifar100-20t/lwf/adamw0.05/shared/jlsd}{0.3}
\pndef{e13/cifar100-20t/lwf/adamw0.05/shared/n}{10}
\pndef{e13/cifar100-20t/lwf/adamw0.05/shared/norm}{1.135}
\pndef{e13/cifar100-20t/lwf/adamw0.05/shared/normlast}{1.144}
\pndef{e13/cifar100-20t/lwf/adamw0.05/shared/normlastsd}{0.019}
\pndef{e13/cifar100-20t/lwf/adamw0.05/shared/normsd}{0.014}
\pndef{e13/cifar100-20t/lwf/adamw0.05/shared/probe}{85.0}
\pndef{e13/cifar100-20t/lwf/adamw0.05/shared/probesd}{0.4}
\pndef{e13/cifar100-20t/lwf/adamw0.05/shared/seeds}{70.7, 68.9, 71.4, 67.8, 71.6, 70.8, 71.5, 69.1, 72.4, 73.1}
\pndef{e13/cifar100-20t/lwf/adamw0.1/shared/acc}{69.5}
\pndef{e13/cifar100-20t/lwf/adamw0.1/shared/accsd}{1.6}
\pndef{e13/cifar100-20t/lwf/adamw0.1/shared/drop}{18.9}
\pndef{e13/cifar100-20t/lwf/adamw0.1/shared/dropsd}{1.7}
\pndef{e13/cifar100-20t/lwf/adamw0.1/shared/jl}{87.5}
\pndef{e13/cifar100-20t/lwf/adamw0.1/shared/jlsd}{0.3}
\pndef{e13/cifar100-20t/lwf/adamw0.1/shared/n}{5}
\pndef{e13/cifar100-20t/lwf/adamw0.1/shared/norm}{1.118}
\pndef{e13/cifar100-20t/lwf/adamw0.1/shared/normlast}{1.158}
\pndef{e13/cifar100-20t/lwf/adamw0.1/shared/normlastsd}{0.011}
\pndef{e13/cifar100-20t/lwf/adamw0.1/shared/normsd}{0.013}
\pndef{e13/cifar100-20t/lwf/adamw0.1/shared/probe}{85.0}
\pndef{e13/cifar100-20t/lwf/adamw0.1/shared/probesd}{0.5}
\pndef{e13/cifar100-20t/lwf/adamw0.1/shared/seeds}{71.0, 67.4, 71.4, 69.1, 68.7}
\pndef{e13/cifar100-20t/lwf/adamw1e-2/shared/acc}{70.8}
\pndef{e13/cifar100-20t/lwf/adamw1e-2/shared/accsd}{1.7}
\pndef{e13/cifar100-20t/lwf/adamw1e-2/shared/drop}{17.5}
\pndef{e13/cifar100-20t/lwf/adamw1e-2/shared/dropsd}{1.6}
\pndef{e13/cifar100-20t/lwf/adamw1e-2/shared/jl}{87.4}
\pndef{e13/cifar100-20t/lwf/adamw1e-2/shared/jlsd}{0.2}
\pndef{e13/cifar100-20t/lwf/adamw1e-2/shared/n}{5}
\pndef{e13/cifar100-20t/lwf/adamw1e-2/shared/norm}{1.133}
\pndef{e13/cifar100-20t/lwf/adamw1e-2/shared/normlast}{1.132}
\pndef{e13/cifar100-20t/lwf/adamw1e-2/shared/normlastsd}{0.023}
\pndef{e13/cifar100-20t/lwf/adamw1e-2/shared/normsd}{0.014}
\pndef{e13/cifar100-20t/lwf/adamw1e-2/shared/probe}{85.1}
\pndef{e13/cifar100-20t/lwf/adamw1e-2/shared/probesd}{0.3}
\pndef{e13/cifar100-20t/lwf/adamw1e-2/shared/seeds}{72.7, 68.4, 71.9, 70.2, 70.9}
\pndef{e13/cifar100-20t/lwf/adamw1e-3/shared/acc}{71.4}
\pndef{e13/cifar100-20t/lwf/adamw1e-3/shared/accsd}{1.9}
\pndef{e13/cifar100-20t/lwf/adamw1e-3/shared/drop}{16.8}
\pndef{e13/cifar100-20t/lwf/adamw1e-3/shared/dropsd}{1.9}
\pndef{e13/cifar100-20t/lwf/adamw1e-3/shared/jl}{87.4}
\pndef{e13/cifar100-20t/lwf/adamw1e-3/shared/jlsd}{0.2}
\pndef{e13/cifar100-20t/lwf/adamw1e-3/shared/n}{5}
\pndef{e13/cifar100-20t/lwf/adamw1e-3/shared/norm}{1.140}
\pndef{e13/cifar100-20t/lwf/adamw1e-3/shared/normlast}{1.127}
\pndef{e13/cifar100-20t/lwf/adamw1e-3/shared/normlastsd}{0.011}
\pndef{e13/cifar100-20t/lwf/adamw1e-3/shared/normsd}{0.009}
\pndef{e13/cifar100-20t/lwf/adamw1e-3/shared/probe}{85.1}
\pndef{e13/cifar100-20t/lwf/adamw1e-3/shared/probesd}{0.6}
\pndef{e13/cifar100-20t/lwf/adamw1e-3/shared/seeds}{72.5, 69.9, 74.0, 69.4, 71.4}
\pndef{e13/cifar100-20t/lwf/adamw1e-4/shared/acc}{71.3}
\pndef{e13/cifar100-20t/lwf/adamw1e-4/shared/accsd}{0.9}
\pndef{e13/cifar100-20t/lwf/adamw1e-4/shared/drop}{17.1}
\pndef{e13/cifar100-20t/lwf/adamw1e-4/shared/dropsd}{0.9}
\pndef{e13/cifar100-20t/lwf/adamw1e-4/shared/jl}{87.5}
\pndef{e13/cifar100-20t/lwf/adamw1e-4/shared/jlsd}{0.4}
\pndef{e13/cifar100-20t/lwf/adamw1e-4/shared/n}{5}
\pndef{e13/cifar100-20t/lwf/adamw1e-4/shared/norm}{1.140}
\pndef{e13/cifar100-20t/lwf/adamw1e-4/shared/normlast}{1.117}
\pndef{e13/cifar100-20t/lwf/adamw1e-4/shared/normlastsd}{0.026}
\pndef{e13/cifar100-20t/lwf/adamw1e-4/shared/normsd}{0.009}
\pndef{e13/cifar100-20t/lwf/adamw1e-4/shared/probe}{85.1}
\pndef{e13/cifar100-20t/lwf/adamw1e-4/shared/probesd}{0.3}
\pndef{e13/cifar100-20t/lwf/adamw1e-4/shared/seeds}{72.2, 70.5, 72.0, 70.1, 71.7}
\pndef{e13/cifar100-20t/lwf/sgd1e-4/shared/acc}{72.3}
\pndef{e13/cifar100-20t/lwf/sgd1e-4/shared/accsd}{1.0}
\pndef{e13/cifar100-20t/lwf/sgd1e-4/shared/drop}{12.0}
\pndef{e13/cifar100-20t/lwf/sgd1e-4/shared/dropsd}{1.2}
\pndef{e13/cifar100-20t/lwf/sgd1e-4/shared/jl}{83.7}
\pndef{e13/cifar100-20t/lwf/sgd1e-4/shared/jlsd}{0.4}
\pndef{e13/cifar100-20t/lwf/sgd1e-4/shared/n}{5}
\pndef{e13/cifar100-20t/lwf/sgd1e-4/shared/norm}{0.817}
\pndef{e13/cifar100-20t/lwf/sgd1e-4/shared/normlast}{0.971}
\pndef{e13/cifar100-20t/lwf/sgd1e-4/shared/normlastsd}{0.005}
\pndef{e13/cifar100-20t/lwf/sgd1e-4/shared/normsd}{0.003}
\pndef{e13/cifar100-20t/lwf/sgd1e-4/shared/probe}{82.7}
\pndef{e13/cifar100-20t/lwf/sgd1e-4/shared/probesd}{0.5}
\pndef{e13/cifar100-20t/lwf/sgd1e-4/shared/seeds}{73.9, 71.7, 71.5, 72.3, 71.9}
\pndef{e13/cifar100-20t/uniform/adam0/separate/acc}{30.1}
\pndef{e13/cifar100-20t/uniform/adam0/separate/accsd}{5.3}
\pndef{e13/cifar100-20t/uniform/adam0/separate/drop}{59.3}
\pndef{e13/cifar100-20t/uniform/adam0/separate/dropsd}{5.4}
\pndef{e13/cifar100-20t/uniform/adam0/separate/jl}{86.4}
\pndef{e13/cifar100-20t/uniform/adam0/separate/jlsd}{0.4}
\pndef{e13/cifar100-20t/uniform/adam0/separate/n}{5}
\pndef{e13/cifar100-20t/uniform/adam0/separate/norm}{1.000}
\pndef{e13/cifar100-20t/uniform/adam0/separate/normlast}{1.000}
\pndef{e13/cifar100-20t/uniform/adam0/separate/normlastsd}{0.000}
\pndef{e13/cifar100-20t/uniform/adam0/separate/normsd}{0.000}
\pndef{e13/cifar100-20t/uniform/adam0/separate/probe}{76.3}
\pndef{e13/cifar100-20t/uniform/adam0/separate/probesd}{1.0}
\pndef{e13/cifar100-20t/uniform/adam0/separate/seeds}{24.4, 30.5, 38.5, 30.1, 27.0}
\pndef{e13/cifar100-20t/uniform/adam0/shared/acc}{28.3}
\pndef{e13/cifar100-20t/uniform/adam0/shared/accsd}{3.0}
\pndef{e13/cifar100-20t/uniform/adam0/shared/drop}{61.3}
\pndef{e13/cifar100-20t/uniform/adam0/shared/dropsd}{3.2}
\pndef{e13/cifar100-20t/uniform/adam0/shared/jl}{86.6}
\pndef{e13/cifar100-20t/uniform/adam0/shared/jlsd}{0.1}
\pndef{e13/cifar100-20t/uniform/adam0/shared/n}{5}
\pndef{e13/cifar100-20t/uniform/adam0/shared/norm}{1.000}
\pndef{e13/cifar100-20t/uniform/adam0/shared/normlast}{1.000}
\pndef{e13/cifar100-20t/uniform/adam0/shared/normlastsd}{0.000}
\pndef{e13/cifar100-20t/uniform/adam0/shared/normsd}{0.000}
\pndef{e13/cifar100-20t/uniform/adam0/shared/probe}{75.8}
\pndef{e13/cifar100-20t/uniform/adam0/shared/probesd}{0.7}
\pndef{e13/cifar100-20t/uniform/adam0/shared/seeds}{28.1, 31.4, 29.2, 29.5, 23.3}
\pndef{e13/cifar100-20t/uniform/adam0/shared_reinit/acc}{28.2}
\pndef{e13/cifar100-20t/uniform/adam0/shared_reinit/accsd}{3.4}
\pndef{e13/cifar100-20t/uniform/adam0/shared_reinit/drop}{61.3}
\pndef{e13/cifar100-20t/uniform/adam0/shared_reinit/dropsd}{3.7}
\pndef{e13/cifar100-20t/uniform/adam0/shared_reinit/jl}{86.5}
\pndef{e13/cifar100-20t/uniform/adam0/shared_reinit/jlsd}{0.7}
\pndef{e13/cifar100-20t/uniform/adam0/shared_reinit/n}{5}
\pndef{e13/cifar100-20t/uniform/adam0/shared_reinit/norm}{1.000}
\pndef{e13/cifar100-20t/uniform/adam0/shared_reinit/normlast}{1.000}
\pndef{e13/cifar100-20t/uniform/adam0/shared_reinit/normlastsd}{0.000}
\pndef{e13/cifar100-20t/uniform/adam0/shared_reinit/normsd}{0.000}
\pndef{e13/cifar100-20t/uniform/adam0/shared_reinit/probe}{76.1}
\pndef{e13/cifar100-20t/uniform/adam0/shared_reinit/probesd}{0.9}
\pndef{e13/cifar100-20t/uniform/adam0/shared_reinit/seeds}{32.1, 28.5, 26.5, 30.5, 23.5}
\pndef{e13/cifar100-20t/uniform/adaml21e-4/separate/acc}{26.1}
\pndef{e13/cifar100-20t/uniform/adaml21e-4/separate/accsd}{0.7}
\pndef{e13/cifar100-20t/uniform/adaml21e-4/separate/drop}{63.2}
\pndef{e13/cifar100-20t/uniform/adaml21e-4/separate/dropsd}{0.2}
\pndef{e13/cifar100-20t/uniform/adaml21e-4/separate/jl}{86.1}
\pndef{e13/cifar100-20t/uniform/adaml21e-4/separate/jlsd}{0.7}
\pndef{e13/cifar100-20t/uniform/adaml21e-4/separate/n}{5}
\pndef{e13/cifar100-20t/uniform/adaml21e-4/separate/norm}{1.000}
\pndef{e13/cifar100-20t/uniform/adaml21e-4/separate/normlast}{1.000}
\pndef{e13/cifar100-20t/uniform/adaml21e-4/separate/normlastsd}{0.000}
\pndef{e13/cifar100-20t/uniform/adaml21e-4/separate/normsd}{0.000}
\pndef{e13/cifar100-20t/uniform/adaml21e-4/separate/probe}{71.6}
\pndef{e13/cifar100-20t/uniform/adaml21e-4/separate/probesd}{1.3}
\pndef{e13/cifar100-20t/uniform/adaml21e-4/separate/seeds}{26.7, 25.3, 26.9, 25.4, 26.1}
\pndef{e13/cifar100-20t/uniform/adaml21e-4/shared/acc}{23.2}
\pndef{e13/cifar100-20t/uniform/adaml21e-4/shared/accsd}{1.4}
\pndef{e13/cifar100-20t/uniform/adaml21e-4/shared/drop}{65.3}
\pndef{e13/cifar100-20t/uniform/adaml21e-4/shared/dropsd}{2.2}
\pndef{e13/cifar100-20t/uniform/adaml21e-4/shared/jl}{85.2}
\pndef{e13/cifar100-20t/uniform/adaml21e-4/shared/jlsd}{0.8}
\pndef{e13/cifar100-20t/uniform/adaml21e-4/shared/n}{5}
\pndef{e13/cifar100-20t/uniform/adaml21e-4/shared/norm}{0.000}
\pndef{e13/cifar100-20t/uniform/adaml21e-4/shared/normlast}{0.000}
\pndef{e13/cifar100-20t/uniform/adaml21e-4/shared/normlastsd}{0.000}
\pndef{e13/cifar100-20t/uniform/adaml21e-4/shared/normsd}{0.000}
\pndef{e13/cifar100-20t/uniform/adaml21e-4/shared/probe}{64.6}
\pndef{e13/cifar100-20t/uniform/adaml21e-4/shared/probesd}{0.2}
\pndef{e13/cifar100-20t/uniform/adaml21e-4/shared/seeds}{22.2, 23.6, 21.8, 23.0, 25.3}
\pndef{e13/cifar100-20t/uniform/adaml21e-4/shared_reinit/acc}{22.6}
\pndef{e13/cifar100-20t/uniform/adaml21e-4/shared_reinit/accsd}{0.8}
\pndef{e13/cifar100-20t/uniform/adaml21e-4/shared_reinit/drop}{67.3}
\pndef{e13/cifar100-20t/uniform/adaml21e-4/shared_reinit/dropsd}{1.0}
\pndef{e13/cifar100-20t/uniform/adaml21e-4/shared_reinit/jl}{86.5}
\pndef{e13/cifar100-20t/uniform/adaml21e-4/shared_reinit/jlsd}{0.8}
\pndef{e13/cifar100-20t/uniform/adaml21e-4/shared_reinit/n}{5}
\pndef{e13/cifar100-20t/uniform/adaml21e-4/shared_reinit/norm}{0.000}
\pndef{e13/cifar100-20t/uniform/adaml21e-4/shared_reinit/normlast}{0.002}
\pndef{e13/cifar100-20t/uniform/adaml21e-4/shared_reinit/normlastsd}{0.001}
\pndef{e13/cifar100-20t/uniform/adaml21e-4/shared_reinit/normsd}{0.000}
\pndef{e13/cifar100-20t/uniform/adaml21e-4/shared_reinit/probe}{73.0}
\pndef{e13/cifar100-20t/uniform/adaml21e-4/shared_reinit/probesd}{1.4}
\pndef{e13/cifar100-20t/uniform/adaml21e-4/shared_reinit/seeds}{23.0, 23.5, 22.3, 21.5, 22.8}
\pndef{e13/cifar100-20t/uniform/adaml25e-4/separate/acc}{25.3}
\pndef{e13/cifar100-20t/uniform/adaml25e-4/separate/accsd}{1.2}
\pndef{e13/cifar100-20t/uniform/adaml25e-4/separate/drop}{62.3}
\pndef{e13/cifar100-20t/uniform/adaml25e-4/separate/dropsd}{1.0}
\pndef{e13/cifar100-20t/uniform/adaml25e-4/separate/jl}{84.5}
\pndef{e13/cifar100-20t/uniform/adaml25e-4/separate/jlsd}{0.5}
\pndef{e13/cifar100-20t/uniform/adaml25e-4/separate/n}{5}
\pndef{e13/cifar100-20t/uniform/adaml25e-4/separate/norm}{1.000}
\pndef{e13/cifar100-20t/uniform/adaml25e-4/separate/normlast}{1.000}
\pndef{e13/cifar100-20t/uniform/adaml25e-4/separate/normlastsd}{0.000}
\pndef{e13/cifar100-20t/uniform/adaml25e-4/separate/normsd}{0.000}
\pndef{e13/cifar100-20t/uniform/adaml25e-4/separate/probe}{67.2}
\pndef{e13/cifar100-20t/uniform/adaml25e-4/separate/probesd}{1.3}
\pndef{e13/cifar100-20t/uniform/adaml25e-4/separate/seeds}{25.9, 24.3, 27.1, 24.2, 25.3}
\pndef{e13/cifar100-20t/uniform/adaml25e-4/shared/acc}{23.7}
\pndef{e13/cifar100-20t/uniform/adaml25e-4/shared/accsd}{0.6}
\pndef{e13/cifar100-20t/uniform/adaml25e-4/shared/drop}{61.1}
\pndef{e13/cifar100-20t/uniform/adaml25e-4/shared/dropsd}{1.9}
\pndef{e13/cifar100-20t/uniform/adaml25e-4/shared/jl}{81.8}
\pndef{e13/cifar100-20t/uniform/adaml25e-4/shared/jlsd}{1.6}
\pndef{e13/cifar100-20t/uniform/adaml25e-4/shared/n}{5}
\pndef{e13/cifar100-20t/uniform/adaml25e-4/shared/norm}{0.000}
\pndef{e13/cifar100-20t/uniform/adaml25e-4/shared/normlast}{0.001}
\pndef{e13/cifar100-20t/uniform/adaml25e-4/shared/normlastsd}{0.000}
\pndef{e13/cifar100-20t/uniform/adaml25e-4/shared/normsd}{0.000}
\pndef{e13/cifar100-20t/uniform/adaml25e-4/shared/probe}{58.3}
\pndef{e13/cifar100-20t/uniform/adaml25e-4/shared/probesd}{0.8}
\pndef{e13/cifar100-20t/uniform/adaml25e-4/shared/seeds}{24.1, 23.4, 23.9, 22.8, 24.4}
\pndef{e13/cifar100-20t/uniform/adaml25e-4/shared_reinit/acc}{23.1}
\pndef{e13/cifar100-20t/uniform/adaml25e-4/shared_reinit/accsd}{2.0}
\pndef{e13/cifar100-20t/uniform/adaml25e-4/shared_reinit/drop}{65.4}
\pndef{e13/cifar100-20t/uniform/adaml25e-4/shared_reinit/dropsd}{1.9}
\pndef{e13/cifar100-20t/uniform/adaml25e-4/shared_reinit/jl}{85.2}
\pndef{e13/cifar100-20t/uniform/adaml25e-4/shared_reinit/jlsd}{0.6}
\pndef{e13/cifar100-20t/uniform/adaml25e-4/shared_reinit/n}{5}
\pndef{e13/cifar100-20t/uniform/adaml25e-4/shared_reinit/norm}{0.000}
\pndef{e13/cifar100-20t/uniform/adaml25e-4/shared_reinit/normlast}{0.006}
\pndef{e13/cifar100-20t/uniform/adaml25e-4/shared_reinit/normlastsd}{0.001}
\pndef{e13/cifar100-20t/uniform/adaml25e-4/shared_reinit/normsd}{0.000}
\pndef{e13/cifar100-20t/uniform/adaml25e-4/shared_reinit/probe}{67.5}
\pndef{e13/cifar100-20t/uniform/adaml25e-4/shared_reinit/probesd}{0.6}
\pndef{e13/cifar100-20t/uniform/adaml25e-4/shared_reinit/seeds}{26.2, 23.2, 21.8, 23.5, 20.8}
\pndef{e13/cifar100-20t/uniform/adaml2masked5e-4/separate/acc}{26.4}
\pndef{e13/cifar100-20t/uniform/adaml2masked5e-4/separate/accsd}{1.7}
\pndef{e13/cifar100-20t/uniform/adaml2masked5e-4/separate/drop}{62.3}
\pndef{e13/cifar100-20t/uniform/adaml2masked5e-4/separate/dropsd}{1.9}
\pndef{e13/cifar100-20t/uniform/adaml2masked5e-4/separate/jl}{85.6}
\pndef{e13/cifar100-20t/uniform/adaml2masked5e-4/separate/jlsd}{0.6}
\pndef{e13/cifar100-20t/uniform/adaml2masked5e-4/separate/n}{5}
\pndef{e13/cifar100-20t/uniform/adaml2masked5e-4/separate/norm}{1.000}
\pndef{e13/cifar100-20t/uniform/adaml2masked5e-4/separate/normlast}{1.000}
\pndef{e13/cifar100-20t/uniform/adaml2masked5e-4/separate/normlastsd}{0.000}
\pndef{e13/cifar100-20t/uniform/adaml2masked5e-4/separate/normsd}{0.000}
\pndef{e13/cifar100-20t/uniform/adaml2masked5e-4/separate/probe}{70.8}
\pndef{e13/cifar100-20t/uniform/adaml2masked5e-4/separate/probesd}{0.5}
\pndef{e13/cifar100-20t/uniform/adaml2masked5e-4/separate/seeds}{24.1, 25.9, 28.5, 26.2, 27.3}
\pndef{e13/cifar100-20t/uniform/adaml2masked5e-4/shared/acc}{28.5}
\pndef{e13/cifar100-20t/uniform/adaml2masked5e-4/shared/accsd}{2.0}
\pndef{e13/cifar100-20t/uniform/adaml2masked5e-4/shared/drop}{60.2}
\pndef{e13/cifar100-20t/uniform/adaml2masked5e-4/shared/dropsd}{2.2}
\pndef{e13/cifar100-20t/uniform/adaml2masked5e-4/shared/jl}{85.7}
\pndef{e13/cifar100-20t/uniform/adaml2masked5e-4/shared/jlsd}{0.2}
\pndef{e13/cifar100-20t/uniform/adaml2masked5e-4/shared/n}{5}
\pndef{e13/cifar100-20t/uniform/adaml2masked5e-4/shared/norm}{1.000}
\pndef{e13/cifar100-20t/uniform/adaml2masked5e-4/shared/normlast}{1.000}
\pndef{e13/cifar100-20t/uniform/adaml2masked5e-4/shared/normlastsd}{0.000}
\pndef{e13/cifar100-20t/uniform/adaml2masked5e-4/shared/normsd}{0.000}
\pndef{e13/cifar100-20t/uniform/adaml2masked5e-4/shared/probe}{71.4}
\pndef{e13/cifar100-20t/uniform/adaml2masked5e-4/shared/probesd}{1.2}
\pndef{e13/cifar100-20t/uniform/adaml2masked5e-4/shared/seeds}{25.9, 31.2, 27.7, 28.3, 29.5}
\pndef{e13/cifar100-20t/uniform/adamw0.05/separate/acc}{28.4}
\pndef{e13/cifar100-20t/uniform/adamw0.05/separate/accsd}{4.3}
\pndef{e13/cifar100-20t/uniform/adamw0.05/separate/drop}{61.1}
\pndef{e13/cifar100-20t/uniform/adamw0.05/separate/dropsd}{4.5}
\pndef{e13/cifar100-20t/uniform/adamw0.05/separate/jl}{86.4}
\pndef{e13/cifar100-20t/uniform/adamw0.05/separate/jlsd}{0.4}
\pndef{e13/cifar100-20t/uniform/adamw0.05/separate/n}{5}
\pndef{e13/cifar100-20t/uniform/adamw0.05/separate/norm}{1.000}
\pndef{e13/cifar100-20t/uniform/adamw0.05/separate/normlast}{1.000}
\pndef{e13/cifar100-20t/uniform/adamw0.05/separate/normlastsd}{0.000}
\pndef{e13/cifar100-20t/uniform/adamw0.05/separate/normsd}{0.000}
\pndef{e13/cifar100-20t/uniform/adamw0.05/separate/probe}{75.6}
\pndef{e13/cifar100-20t/uniform/adamw0.05/separate/probesd}{0.7}
\pndef{e13/cifar100-20t/uniform/adamw0.05/separate/seeds}{28.4, 31.6, 32.9, 27.2, 21.8}
\pndef{e13/cifar100-20t/uniform/adamw0.05/shared/acc}{29.3}
\pndef{e13/cifar100-20t/uniform/adamw0.05/shared/accsd}{3.4}
\pndef{e13/cifar100-20t/uniform/adamw0.05/shared/drop}{60.3}
\pndef{e13/cifar100-20t/uniform/adamw0.05/shared/dropsd}{3.3}
\pndef{e13/cifar100-20t/uniform/adamw0.05/shared/jl}{86.6}
\pndef{e13/cifar100-20t/uniform/adamw0.05/shared/jlsd}{0.7}
\pndef{e13/cifar100-20t/uniform/adamw0.05/shared/n}{5}
\pndef{e13/cifar100-20t/uniform/adamw0.05/shared/norm}{0.955}
\pndef{e13/cifar100-20t/uniform/adamw0.05/shared/normlast}{0.995}
\pndef{e13/cifar100-20t/uniform/adamw0.05/shared/normlastsd}{0.000}
\pndef{e13/cifar100-20t/uniform/adamw0.05/shared/normsd}{0.000}
\pndef{e13/cifar100-20t/uniform/adamw0.05/shared/probe}{75.8}
\pndef{e13/cifar100-20t/uniform/adamw0.05/shared/probesd}{1.2}
\pndef{e13/cifar100-20t/uniform/adamw0.05/shared/seeds}{28.8, 32.0, 32.3, 29.6, 23.8}
\pndef{e13/cifar100-20t/uniform/sgd1e-4/separate/acc}{43.2}
\pndef{e13/cifar100-20t/uniform/sgd1e-4/separate/accsd}{3.7}
\pndef{e13/cifar100-20t/uniform/sgd1e-4/separate/drop}{43.6}
\pndef{e13/cifar100-20t/uniform/sgd1e-4/separate/dropsd}{3.7}
\pndef{e13/cifar100-20t/uniform/sgd1e-4/separate/jl}{84.7}
\pndef{e13/cifar100-20t/uniform/sgd1e-4/separate/jlsd}{0.2}
\pndef{e13/cifar100-20t/uniform/sgd1e-4/separate/n}{5}
\pndef{e13/cifar100-20t/uniform/sgd1e-4/separate/norm}{1.000}
\pndef{e13/cifar100-20t/uniform/sgd1e-4/separate/normlast}{1.000}
\pndef{e13/cifar100-20t/uniform/sgd1e-4/separate/normlastsd}{0.000}
\pndef{e13/cifar100-20t/uniform/sgd1e-4/separate/normsd}{0.000}
\pndef{e13/cifar100-20t/uniform/sgd1e-4/separate/probe}{77.7}
\pndef{e13/cifar100-20t/uniform/sgd1e-4/separate/probesd}{0.8}
\pndef{e13/cifar100-20t/uniform/sgd1e-4/separate/seeds}{48.7, 38.8, 41.8, 42.2, 44.8}
\pndef{e13/cifar100-20t/uniform/sgd1e-4/shared/acc}{45.6}
\pndef{e13/cifar100-20t/uniform/sgd1e-4/shared/accsd}{3.1}
\pndef{e13/cifar100-20t/uniform/sgd1e-4/shared/drop}{41.2}
\pndef{e13/cifar100-20t/uniform/sgd1e-4/shared/dropsd}{3.4}
\pndef{e13/cifar100-20t/uniform/sgd1e-4/shared/jl}{84.7}
\pndef{e13/cifar100-20t/uniform/sgd1e-4/shared/jlsd}{0.3}
\pndef{e13/cifar100-20t/uniform/sgd1e-4/shared/n}{5}
\pndef{e13/cifar100-20t/uniform/sgd1e-4/shared/norm}{0.959}
\pndef{e13/cifar100-20t/uniform/sgd1e-4/shared/normlast}{0.996}
\pndef{e13/cifar100-20t/uniform/sgd1e-4/shared/normlastsd}{0.000}
\pndef{e13/cifar100-20t/uniform/sgd1e-4/shared/normsd}{0.000}
\pndef{e13/cifar100-20t/uniform/sgd1e-4/shared/probe}{78.1}
\pndef{e13/cifar100-20t/uniform/sgd1e-4/shared/probesd}{0.4}
\pndef{e13/cifar100-20t/uniform/sgd1e-4/shared/seeds}{42.1, 45.2, 47.6, 43.2, 49.7}
\pndef{e13/cifar100-5t/der/adam0/shared/acc}{73.6}
\pndef{e13/cifar100-5t/der/adam0/shared/accsd}{1.1}
\pndef{e13/cifar100-5t/der/adam0/shared/drop}{3.9}
\pndef{e13/cifar100-5t/der/adam0/shared/dropsd}{1.3}
\pndef{e13/cifar100-5t/der/adam0/shared/jl}{76.7}
\pndef{e13/cifar100-5t/der/adam0/shared/jlsd}{0.3}
\pndef{e13/cifar100-5t/der/adam0/shared/n}{5}
\pndef{e13/cifar100-5t/der/adam0/shared/norm}{1.166}
\pndef{e13/cifar100-5t/der/adam0/shared/normlast}{1.084}
\pndef{e13/cifar100-5t/der/adam0/shared/normlastsd}{0.009}
\pndef{e13/cifar100-5t/der/adam0/shared/normsd}{0.011}
\pndef{e13/cifar100-5t/der/adam0/shared/probe}{77.8}
\pndef{e13/cifar100-5t/der/adam0/shared/probesd}{0.6}
\pndef{e13/cifar100-5t/der/adam0/shared/seeds}{73.2, 74.7, 74.7, 72.4, 72.9}
\pndef{e13/cifar100-5t/der/adaml21e-4/shared/acc}{71.1}
\pndef{e13/cifar100-5t/der/adaml21e-4/shared/accsd}{0.4}
\pndef{e13/cifar100-5t/der/adaml21e-4/shared/drop}{5.3}
\pndef{e13/cifar100-5t/der/adaml21e-4/shared/dropsd}{0.6}
\pndef{e13/cifar100-5t/der/adaml21e-4/shared/jl}{75.4}
\pndef{e13/cifar100-5t/der/adaml21e-4/shared/jlsd}{0.6}
\pndef{e13/cifar100-5t/der/adaml21e-4/shared/n}{5}
\pndef{e13/cifar100-5t/der/adaml21e-4/shared/norm}{1.215}
\pndef{e13/cifar100-5t/der/adaml21e-4/shared/normlast}{1.129}
\pndef{e13/cifar100-5t/der/adaml21e-4/shared/normlastsd}{0.026}
\pndef{e13/cifar100-5t/der/adaml21e-4/shared/normsd}{0.018}
\pndef{e13/cifar100-5t/der/adaml21e-4/shared/probe}{76.7}
\pndef{e13/cifar100-5t/der/adaml21e-4/shared/probesd}{1.0}
\pndef{e13/cifar100-5t/der/adaml21e-4/shared/seeds}{71.0, 71.7, 71.4, 70.9, 70.7}
\pndef{e13/cifar100-5t/der/adaml25e-4/shared/acc}{67.7}
\pndef{e13/cifar100-5t/der/adaml25e-4/shared/accsd}{0.8}
\pndef{e13/cifar100-5t/der/adaml25e-4/shared/drop}{7.4}
\pndef{e13/cifar100-5t/der/adaml25e-4/shared/dropsd}{1.0}
\pndef{e13/cifar100-5t/der/adaml25e-4/shared/jl}{73.7}
\pndef{e13/cifar100-5t/der/adaml25e-4/shared/jlsd}{0.5}
\pndef{e13/cifar100-5t/der/adaml25e-4/shared/n}{5}
\pndef{e13/cifar100-5t/der/adaml25e-4/shared/norm}{1.338}
\pndef{e13/cifar100-5t/der/adaml25e-4/shared/normlast}{1.206}
\pndef{e13/cifar100-5t/der/adaml25e-4/shared/normlastsd}{0.024}
\pndef{e13/cifar100-5t/der/adaml25e-4/shared/normsd}{0.020}
\pndef{e13/cifar100-5t/der/adaml25e-4/shared/probe}{74.4}
\pndef{e13/cifar100-5t/der/adaml25e-4/shared/probesd}{0.9}
\pndef{e13/cifar100-5t/der/adaml25e-4/shared/seeds}{67.2, 68.8, 67.6, 66.8, 68.1}
\pndef{e13/cifar100-5t/der/adamw0.05/shared/acc}{74.3}
\pndef{e13/cifar100-5t/der/adamw0.05/shared/accsd}{1.0}
\pndef{e13/cifar100-5t/der/adamw0.05/shared/drop}{3.4}
\pndef{e13/cifar100-5t/der/adamw0.05/shared/dropsd}{0.9}
\pndef{e13/cifar100-5t/der/adamw0.05/shared/jl}{77.0}
\pndef{e13/cifar100-5t/der/adamw0.05/shared/jlsd}{0.5}
\pndef{e13/cifar100-5t/der/adamw0.05/shared/n}{5}
\pndef{e13/cifar100-5t/der/adamw0.05/shared/norm}{1.161}
\pndef{e13/cifar100-5t/der/adamw0.05/shared/normlast}{1.078}
\pndef{e13/cifar100-5t/der/adamw0.05/shared/normlastsd}{0.011}
\pndef{e13/cifar100-5t/der/adamw0.05/shared/normsd}{0.014}
\pndef{e13/cifar100-5t/der/adamw0.05/shared/probe}{77.6}
\pndef{e13/cifar100-5t/der/adamw0.05/shared/probesd}{1.1}
\pndef{e13/cifar100-5t/der/adamw0.05/shared/seeds}{73.8, 74.8, 75.9, 73.5, 73.6}
\pndef{e13/cifar100-5t/der/sgd1e-4/shared/acc}{70.5}
\pndef{e13/cifar100-5t/der/sgd1e-4/shared/accsd}{1.2}
\pndef{e13/cifar100-5t/der/sgd1e-4/shared/drop}{3.3}
\pndef{e13/cifar100-5t/der/sgd1e-4/shared/dropsd}{0.7}
\pndef{e13/cifar100-5t/der/sgd1e-4/shared/jl}{73.2}
\pndef{e13/cifar100-5t/der/sgd1e-4/shared/jlsd}{0.9}
\pndef{e13/cifar100-5t/der/sgd1e-4/shared/n}{5}
\pndef{e13/cifar100-5t/der/sgd1e-4/shared/norm}{1.028}
\pndef{e13/cifar100-5t/der/sgd1e-4/shared/normlast}{1.014}
\pndef{e13/cifar100-5t/der/sgd1e-4/shared/normlastsd}{0.007}
\pndef{e13/cifar100-5t/der/sgd1e-4/shared/normsd}{0.009}
\pndef{e13/cifar100-5t/der/sgd1e-4/shared/probe}{70.4}
\pndef{e13/cifar100-5t/der/sgd1e-4/shared/probesd}{0.5}
\pndef{e13/cifar100-5t/der/sgd1e-4/shared/seeds}{68.9, 70.7, 70.1, 72.1, 70.6}
\pndef{e13/cifar100-5t/er/adam0/shared/acc}{75.7}
\pndef{e13/cifar100-5t/er/adam0/shared/accsd}{0.8}
\pndef{e13/cifar100-5t/er/adam0/shared/drop}{3.2}
\pndef{e13/cifar100-5t/er/adam0/shared/dropsd}{1.0}
\pndef{e13/cifar100-5t/er/adam0/shared/jl}{78.3}
\pndef{e13/cifar100-5t/er/adam0/shared/jlsd}{0.8}
\pndef{e13/cifar100-5t/er/adam0/shared/n}{5}
\pndef{e13/cifar100-5t/er/adam0/shared/norm}{1.291}
\pndef{e13/cifar100-5t/er/adam0/shared/normlast}{1.096}
\pndef{e13/cifar100-5t/er/adam0/shared/normlastsd}{0.010}
\pndef{e13/cifar100-5t/er/adam0/shared/normsd}{0.013}
\pndef{e13/cifar100-5t/er/adam0/shared/probe}{79.4}
\pndef{e13/cifar100-5t/er/adam0/shared/probesd}{0.6}
\pndef{e13/cifar100-5t/er/adam0/shared/seeds}{76.3, 75.3, 75.1, 76.8, 75.2}
\pndef{e13/cifar100-5t/er/adaml21e-4/shared/acc}{71.4}
\pndef{e13/cifar100-5t/er/adaml21e-4/shared/accsd}{0.8}
\pndef{e13/cifar100-5t/er/adaml21e-4/shared/drop}{5.4}
\pndef{e13/cifar100-5t/er/adaml21e-4/shared/dropsd}{1.4}
\pndef{e13/cifar100-5t/er/adaml21e-4/shared/jl}{75.8}
\pndef{e13/cifar100-5t/er/adaml21e-4/shared/jlsd}{1.1}
\pndef{e13/cifar100-5t/er/adaml21e-4/shared/n}{5}
\pndef{e13/cifar100-5t/er/adaml21e-4/shared/norm}{1.326}
\pndef{e13/cifar100-5t/er/adaml21e-4/shared/normlast}{1.108}
\pndef{e13/cifar100-5t/er/adaml21e-4/shared/normlastsd}{0.033}
\pndef{e13/cifar100-5t/er/adaml21e-4/shared/normsd}{0.037}
\pndef{e13/cifar100-5t/er/adaml21e-4/shared/probe}{76.6}
\pndef{e13/cifar100-5t/er/adaml21e-4/shared/probesd}{0.8}
\pndef{e13/cifar100-5t/er/adaml21e-4/shared/seeds}{71.2, 71.4, 71.8, 72.4, 70.3}
\pndef{e13/cifar100-5t/er/adaml25e-4/shared/acc}{67.3}
\pndef{e13/cifar100-5t/er/adaml25e-4/shared/accsd}{1.3}
\pndef{e13/cifar100-5t/er/adaml25e-4/shared/drop}{8.8}
\pndef{e13/cifar100-5t/er/adaml25e-4/shared/dropsd}{1.6}
\pndef{e13/cifar100-5t/er/adaml25e-4/shared/jl}{74.3}
\pndef{e13/cifar100-5t/er/adaml25e-4/shared/jlsd}{1.1}
\pndef{e13/cifar100-5t/er/adaml25e-4/shared/n}{5}
\pndef{e13/cifar100-5t/er/adaml25e-4/shared/norm}{1.287}
\pndef{e13/cifar100-5t/er/adaml25e-4/shared/normlast}{1.065}
\pndef{e13/cifar100-5t/er/adaml25e-4/shared/normlastsd}{0.034}
\pndef{e13/cifar100-5t/er/adaml25e-4/shared/normsd}{0.022}
\pndef{e13/cifar100-5t/er/adaml25e-4/shared/probe}{74.1}
\pndef{e13/cifar100-5t/er/adaml25e-4/shared/probesd}{1.3}
\pndef{e13/cifar100-5t/er/adaml25e-4/shared/seeds}{68.6, 66.6, 67.2, 68.6, 65.6}
\pndef{e13/cifar100-5t/er/adamw0.05/shared/acc}{75.3}
\pndef{e13/cifar100-5t/er/adamw0.05/shared/accsd}{0.7}
\pndef{e13/cifar100-5t/er/adamw0.05/shared/drop}{3.9}
\pndef{e13/cifar100-5t/er/adamw0.05/shared/dropsd}{1.3}
\pndef{e13/cifar100-5t/er/adamw0.05/shared/jl}{78.4}
\pndef{e13/cifar100-5t/er/adamw0.05/shared/jlsd}{1.1}
\pndef{e13/cifar100-5t/er/adamw0.05/shared/n}{5}
\pndef{e13/cifar100-5t/er/adamw0.05/shared/norm}{1.287}
\pndef{e13/cifar100-5t/er/adamw0.05/shared/normlast}{1.086}
\pndef{e13/cifar100-5t/er/adamw0.05/shared/normlastsd}{0.012}
\pndef{e13/cifar100-5t/er/adamw0.05/shared/normsd}{0.014}
\pndef{e13/cifar100-5t/er/adamw0.05/shared/probe}{78.7}
\pndef{e13/cifar100-5t/er/adamw0.05/shared/probesd}{0.5}
\pndef{e13/cifar100-5t/er/adamw0.05/shared/seeds}{75.9, 76.1, 74.7, 74.9, 74.9}
\pndef{e13/cifar100-5t/er/sgd1e-4/shared/acc}{73.7}
\pndef{e13/cifar100-5t/er/sgd1e-4/shared/accsd}{0.3}
\pndef{e13/cifar100-5t/er/sgd1e-4/shared/drop}{0.7}
\pndef{e13/cifar100-5t/er/sgd1e-4/shared/dropsd}{1.0}
\pndef{e13/cifar100-5t/er/sgd1e-4/shared/jl}{74.3}
\pndef{e13/cifar100-5t/er/sgd1e-4/shared/jlsd}{0.7}
\pndef{e13/cifar100-5t/er/sgd1e-4/shared/n}{5}
\pndef{e13/cifar100-5t/er/sgd1e-4/shared/norm}{1.162}
\pndef{e13/cifar100-5t/er/sgd1e-4/shared/normlast}{1.061}
\pndef{e13/cifar100-5t/er/sgd1e-4/shared/normlastsd}{0.014}
\pndef{e13/cifar100-5t/er/sgd1e-4/shared/normsd}{0.011}
\pndef{e13/cifar100-5t/er/sgd1e-4/shared/probe}{74.1}
\pndef{e13/cifar100-5t/er/sgd1e-4/shared/probesd}{0.4}
\pndef{e13/cifar100-5t/er/sgd1e-4/shared/seeds}{73.5, 73.4, 74.1, 74.0, 73.7}
\pndef{e13/cifar100-5t/ewcl100/adam0/shared/acc}{53.9}
\pndef{e13/cifar100-5t/ewcl100/adam0/shared/accsd}{3.5}
\pndef{e13/cifar100-5t/ewcl100/adam0/shared/drop}{34.8}
\pndef{e13/cifar100-5t/ewcl100/adam0/shared/dropsd}{4.4}
\pndef{e13/cifar100-5t/ewcl100/adam0/shared/jl}{81.7}
\pndef{e13/cifar100-5t/ewcl100/adam0/shared/jlsd}{0.3}
\pndef{e13/cifar100-5t/ewcl100/adam0/shared/n}{5}
\pndef{e13/cifar100-5t/ewcl100/adam0/shared/norm}{1.000}
\pndef{e13/cifar100-5t/ewcl100/adam0/shared/normlast}{1.000}
\pndef{e13/cifar100-5t/ewcl100/adam0/shared/normlastsd}{0.000}
\pndef{e13/cifar100-5t/ewcl100/adam0/shared/normsd}{0.000}
\pndef{e13/cifar100-5t/ewcl100/adam0/shared/probe}{79.1}
\pndef{e13/cifar100-5t/ewcl100/adam0/shared/probesd}{0.8}
\pndef{e13/cifar100-5t/ewcl100/adam0/shared/seeds}{52.0, 51.4, 57.2, 58.2, 50.6}
\pndef{e13/cifar100-5t/ewcl100/adaml21e-4/shared/acc}{48.3}
\pndef{e13/cifar100-5t/ewcl100/adaml21e-4/shared/accsd}{2.6}
\pndef{e13/cifar100-5t/ewcl100/adaml21e-4/shared/drop}{41.6}
\pndef{e13/cifar100-5t/ewcl100/adaml21e-4/shared/dropsd}{2.9}
\pndef{e13/cifar100-5t/ewcl100/adaml21e-4/shared/jl}{81.6}
\pndef{e13/cifar100-5t/ewcl100/adaml21e-4/shared/jlsd}{0.5}
\pndef{e13/cifar100-5t/ewcl100/adaml21e-4/shared/n}{5}
\pndef{e13/cifar100-5t/ewcl100/adaml21e-4/shared/norm}{1.000}
\pndef{e13/cifar100-5t/ewcl100/adaml21e-4/shared/normlast}{1.000}
\pndef{e13/cifar100-5t/ewcl100/adaml21e-4/shared/normlastsd}{0.000}
\pndef{e13/cifar100-5t/ewcl100/adaml21e-4/shared/normsd}{0.000}
\pndef{e13/cifar100-5t/ewcl100/adaml21e-4/shared/probe}{78.1}
\pndef{e13/cifar100-5t/ewcl100/adaml21e-4/shared/probesd}{0.6}
\pndef{e13/cifar100-5t/ewcl100/adaml21e-4/shared/seeds}{49.5, 44.1, 48.6, 51.1, 48.0}
\pndef{e13/cifar100-5t/ewcl100/adaml25e-4/shared/acc}{48.5}
\pndef{e13/cifar100-5t/ewcl100/adaml25e-4/shared/accsd}{2.2}
\pndef{e13/cifar100-5t/ewcl100/adaml25e-4/shared/drop}{41.4}
\pndef{e13/cifar100-5t/ewcl100/adaml25e-4/shared/dropsd}{2.4}
\pndef{e13/cifar100-5t/ewcl100/adaml25e-4/shared/jl}{81.6}
\pndef{e13/cifar100-5t/ewcl100/adaml25e-4/shared/jlsd}{0.3}
\pndef{e13/cifar100-5t/ewcl100/adaml25e-4/shared/n}{5}
\pndef{e13/cifar100-5t/ewcl100/adaml25e-4/shared/norm}{0.998}
\pndef{e13/cifar100-5t/ewcl100/adaml25e-4/shared/normlast}{0.998}
\pndef{e13/cifar100-5t/ewcl100/adaml25e-4/shared/normlastsd}{0.001}
\pndef{e13/cifar100-5t/ewcl100/adaml25e-4/shared/normsd}{0.000}
\pndef{e13/cifar100-5t/ewcl100/adaml25e-4/shared/probe}{77.9}
\pndef{e13/cifar100-5t/ewcl100/adaml25e-4/shared/probesd}{0.5}
\pndef{e13/cifar100-5t/ewcl100/adaml25e-4/shared/seeds}{51.8, 46.7, 46.5, 47.9, 49.4}
\pndef{e13/cifar100-5t/ewcl100/adamw0.05/shared/acc}{54.5}
\pndef{e13/cifar100-5t/ewcl100/adamw0.05/shared/accsd}{3.2}
\pndef{e13/cifar100-5t/ewcl100/adamw0.05/shared/drop}{34.6}
\pndef{e13/cifar100-5t/ewcl100/adamw0.05/shared/dropsd}{4.5}
\pndef{e13/cifar100-5t/ewcl100/adamw0.05/shared/jl}{82.2}
\pndef{e13/cifar100-5t/ewcl100/adamw0.05/shared/jlsd}{0.5}
\pndef{e13/cifar100-5t/ewcl100/adamw0.05/shared/n}{5}
\pndef{e13/cifar100-5t/ewcl100/adamw0.05/shared/norm}{1.000}
\pndef{e13/cifar100-5t/ewcl100/adamw0.05/shared/normlast}{1.000}
\pndef{e13/cifar100-5t/ewcl100/adamw0.05/shared/normlastsd}{0.000}
\pndef{e13/cifar100-5t/ewcl100/adamw0.05/shared/normsd}{0.000}
\pndef{e13/cifar100-5t/ewcl100/adamw0.05/shared/probe}{78.1}
\pndef{e13/cifar100-5t/ewcl100/adamw0.05/shared/probesd}{0.5}
\pndef{e13/cifar100-5t/ewcl100/adamw0.05/shared/seeds}{53.3, 52.6, 59.4, 55.9, 51.4}
\pndef{e13/cifar100-5t/ewcl100/sgd1e-4/shared/acc}{61.7}
\pndef{e13/cifar100-5t/ewcl100/sgd1e-4/shared/accsd}{1.7}
\pndef{e13/cifar100-5t/ewcl100/sgd1e-4/shared/drop}{18.1}
\pndef{e13/cifar100-5t/ewcl100/sgd1e-4/shared/dropsd}{2.5}
\pndef{e13/cifar100-5t/ewcl100/sgd1e-4/shared/jl}{76.2}
\pndef{e13/cifar100-5t/ewcl100/sgd1e-4/shared/jlsd}{0.8}
\pndef{e13/cifar100-5t/ewcl100/sgd1e-4/shared/n}{5}
\pndef{e13/cifar100-5t/ewcl100/sgd1e-4/shared/norm}{1.000}
\pndef{e13/cifar100-5t/ewcl100/sgd1e-4/shared/normlast}{1.000}
\pndef{e13/cifar100-5t/ewcl100/sgd1e-4/shared/normlastsd}{0.000}
\pndef{e13/cifar100-5t/ewcl100/sgd1e-4/shared/normsd}{0.000}
\pndef{e13/cifar100-5t/ewcl100/sgd1e-4/shared/probe}{68.7}
\pndef{e13/cifar100-5t/ewcl100/sgd1e-4/shared/probesd}{0.9}
\pndef{e13/cifar100-5t/ewcl100/sgd1e-4/shared/seeds}{60.6, 64.4, 62.4, 60.8, 60.3}
\pndef{e13/cifar100-5t/lwf/adam0/shared/acc}{78.9}
\pndef{e13/cifar100-5t/lwf/adam0/shared/accsd}{0.6}
\pndef{e13/cifar100-5t/lwf/adam0/shared/drop}{4.8}
\pndef{e13/cifar100-5t/lwf/adam0/shared/dropsd}{0.5}
\pndef{e13/cifar100-5t/lwf/adam0/shared/jl}{82.7}
\pndef{e13/cifar100-5t/lwf/adam0/shared/jlsd}{0.4}
\pndef{e13/cifar100-5t/lwf/adam0/shared/n}{5}
\pndef{e13/cifar100-5t/lwf/adam0/shared/norm}{1.159}
\pndef{e13/cifar100-5t/lwf/adam0/shared/normlast}{1.056}
\pndef{e13/cifar100-5t/lwf/adam0/shared/normlastsd}{0.005}
\pndef{e13/cifar100-5t/lwf/adam0/shared/normsd}{0.007}
\pndef{e13/cifar100-5t/lwf/adam0/shared/probe}{80.9}
\pndef{e13/cifar100-5t/lwf/adam0/shared/probesd}{0.5}
\pndef{e13/cifar100-5t/lwf/adam0/shared/seeds}{79.9, 78.7, 78.3, 79.0, 78.6}
\pndef{e13/cifar100-5t/lwf/adaml21e-4/shared/acc}{76.2}
\pndef{e13/cifar100-5t/lwf/adaml21e-4/shared/accsd}{0.7}
\pndef{e13/cifar100-5t/lwf/adaml21e-4/shared/drop}{7.5}
\pndef{e13/cifar100-5t/lwf/adaml21e-4/shared/dropsd}{1.0}
\pndef{e13/cifar100-5t/lwf/adaml21e-4/shared/jl}{82.2}
\pndef{e13/cifar100-5t/lwf/adaml21e-4/shared/jlsd}{0.5}
\pndef{e13/cifar100-5t/lwf/adaml21e-4/shared/n}{5}
\pndef{e13/cifar100-5t/lwf/adaml21e-4/shared/norm}{1.164}
\pndef{e13/cifar100-5t/lwf/adaml21e-4/shared/normlast}{1.063}
\pndef{e13/cifar100-5t/lwf/adaml21e-4/shared/normlastsd}{0.014}
\pndef{e13/cifar100-5t/lwf/adaml21e-4/shared/normsd}{0.009}
\pndef{e13/cifar100-5t/lwf/adaml21e-4/shared/probe}{80.1}
\pndef{e13/cifar100-5t/lwf/adaml21e-4/shared/probesd}{0.7}
\pndef{e13/cifar100-5t/lwf/adaml21e-4/shared/seeds}{76.8, 76.6, 76.6, 75.3, 75.4}
\pndef{e13/cifar100-5t/lwf/adaml25e-4/shared/acc}{72.2}
\pndef{e13/cifar100-5t/lwf/adaml25e-4/shared/accsd}{1.4}
\pndef{e13/cifar100-5t/lwf/adaml25e-4/shared/drop}{13.2}
\pndef{e13/cifar100-5t/lwf/adaml25e-4/shared/dropsd}{2.0}
\pndef{e13/cifar100-5t/lwf/adaml25e-4/shared/jl}{82.8}
\pndef{e13/cifar100-5t/lwf/adaml25e-4/shared/jlsd}{0.2}
\pndef{e13/cifar100-5t/lwf/adaml25e-4/shared/n}{5}
\pndef{e13/cifar100-5t/lwf/adaml25e-4/shared/norm}{1.241}
\pndef{e13/cifar100-5t/lwf/adaml25e-4/shared/normlast}{1.066}
\pndef{e13/cifar100-5t/lwf/adaml25e-4/shared/normlastsd}{0.021}
\pndef{e13/cifar100-5t/lwf/adaml25e-4/shared/normsd}{0.019}
\pndef{e13/cifar100-5t/lwf/adaml25e-4/shared/probe}{79.4}
\pndef{e13/cifar100-5t/lwf/adaml25e-4/shared/probesd}{0.7}
\pndef{e13/cifar100-5t/lwf/adaml25e-4/shared/seeds}{72.8, 73.9, 72.2, 72.3, 70.0}
\pndef{e13/cifar100-5t/lwf/adamw0.05/shared/acc}{78.6}
\pndef{e13/cifar100-5t/lwf/adamw0.05/shared/accsd}{0.6}
\pndef{e13/cifar100-5t/lwf/adamw0.05/shared/drop}{4.9}
\pndef{e13/cifar100-5t/lwf/adamw0.05/shared/dropsd}{0.8}
\pndef{e13/cifar100-5t/lwf/adamw0.05/shared/jl}{82.5}
\pndef{e13/cifar100-5t/lwf/adamw0.05/shared/jlsd}{0.4}
\pndef{e13/cifar100-5t/lwf/adamw0.05/shared/n}{5}
\pndef{e13/cifar100-5t/lwf/adamw0.05/shared/norm}{1.154}
\pndef{e13/cifar100-5t/lwf/adamw0.05/shared/normlast}{1.054}
\pndef{e13/cifar100-5t/lwf/adamw0.05/shared/normlastsd}{0.011}
\pndef{e13/cifar100-5t/lwf/adamw0.05/shared/normsd}{0.008}
\pndef{e13/cifar100-5t/lwf/adamw0.05/shared/probe}{80.9}
\pndef{e13/cifar100-5t/lwf/adamw0.05/shared/probesd}{0.6}
\pndef{e13/cifar100-5t/lwf/adamw0.05/shared/seeds}{79.5, 78.6, 78.0, 78.6, 78.2}
\pndef{e13/cifar100-5t/lwf/sgd1e-4/shared/acc}{75.9}
\pndef{e13/cifar100-5t/lwf/sgd1e-4/shared/accsd}{0.7}
\pndef{e13/cifar100-5t/lwf/sgd1e-4/shared/drop}{2.9}
\pndef{e13/cifar100-5t/lwf/sgd1e-4/shared/dropsd}{0.9}
\pndef{e13/cifar100-5t/lwf/sgd1e-4/shared/jl}{78.2}
\pndef{e13/cifar100-5t/lwf/sgd1e-4/shared/jlsd}{0.8}
\pndef{e13/cifar100-5t/lwf/sgd1e-4/shared/n}{5}
\pndef{e13/cifar100-5t/lwf/sgd1e-4/shared/norm}{0.920}
\pndef{e13/cifar100-5t/lwf/sgd1e-4/shared/normlast}{0.942}
\pndef{e13/cifar100-5t/lwf/sgd1e-4/shared/normlastsd}{0.002}
\pndef{e13/cifar100-5t/lwf/sgd1e-4/shared/normsd}{0.002}
\pndef{e13/cifar100-5t/lwf/sgd1e-4/shared/probe}{74.4}
\pndef{e13/cifar100-5t/lwf/sgd1e-4/shared/probesd}{1.0}
\pndef{e13/cifar100-5t/lwf/sgd1e-4/shared/seeds}{75.8, 76.4, 74.8, 76.4, 76.1}
\pndef{e13/cifar100-5t/uniform/adam0/shared/acc}{41.5}
\pndef{e13/cifar100-5t/uniform/adam0/shared/accsd}{1.3}
\pndef{e13/cifar100-5t/uniform/adam0/shared/drop}{53.6}
\pndef{e13/cifar100-5t/uniform/adam0/shared/dropsd}{1.5}
\pndef{e13/cifar100-5t/uniform/adam0/shared/jl}{84.4}
\pndef{e13/cifar100-5t/uniform/adam0/shared/jlsd}{0.5}
\pndef{e13/cifar100-5t/uniform/adam0/shared/n}{5}
\pndef{e13/cifar100-5t/uniform/adam0/shared/norm}{1.000}
\pndef{e13/cifar100-5t/uniform/adam0/shared/normlast}{1.000}
\pndef{e13/cifar100-5t/uniform/adam0/shared/normlastsd}{0.000}
\pndef{e13/cifar100-5t/uniform/adam0/shared/normsd}{0.000}
\pndef{e13/cifar100-5t/uniform/adam0/shared/probe}{74.2}
\pndef{e13/cifar100-5t/uniform/adam0/shared/probesd}{0.9}
\pndef{e13/cifar100-5t/uniform/adam0/shared/seeds}{42.5, 42.0, 41.7, 42.1, 39.2}
\pndef{e13/cifar100-5t/uniform/adaml21e-4/shared/acc}{33.0}
\pndef{e13/cifar100-5t/uniform/adaml21e-4/shared/accsd}{3.2}
\pndef{e13/cifar100-5t/uniform/adaml21e-4/shared/drop}{62.5}
\pndef{e13/cifar100-5t/uniform/adaml21e-4/shared/dropsd}{4.8}
\pndef{e13/cifar100-5t/uniform/adaml21e-4/shared/jl}{83.0}
\pndef{e13/cifar100-5t/uniform/adaml21e-4/shared/jlsd}{0.7}
\pndef{e13/cifar100-5t/uniform/adaml21e-4/shared/n}{5}
\pndef{e13/cifar100-5t/uniform/adaml21e-4/shared/norm}{0.000}
\pndef{e13/cifar100-5t/uniform/adaml21e-4/shared/normlast}{0.000}
\pndef{e13/cifar100-5t/uniform/adaml21e-4/shared/normlastsd}{0.000}
\pndef{e13/cifar100-5t/uniform/adaml21e-4/shared/normsd}{0.000}
\pndef{e13/cifar100-5t/uniform/adaml21e-4/shared/probe}{72.7}
\pndef{e13/cifar100-5t/uniform/adaml21e-4/shared/probesd}{0.9}
\pndef{e13/cifar100-5t/uniform/adaml21e-4/shared/seeds}{31.4, 34.3, 35.7, 28.0, 35.4}
\pndef{e13/cifar100-5t/uniform/adaml25e-4/shared/acc}{35.9}
\pndef{e13/cifar100-5t/uniform/adaml25e-4/shared/accsd}{2.3}
\pndef{e13/cifar100-5t/uniform/adaml25e-4/shared/drop}{57.6}
\pndef{e13/cifar100-5t/uniform/adaml25e-4/shared/dropsd}{2.4}
\pndef{e13/cifar100-5t/uniform/adaml25e-4/shared/jl}{82.0}
\pndef{e13/cifar100-5t/uniform/adaml25e-4/shared/jlsd}{0.4}
\pndef{e13/cifar100-5t/uniform/adaml25e-4/shared/n}{5}
\pndef{e13/cifar100-5t/uniform/adaml25e-4/shared/norm}{0.000}
\pndef{e13/cifar100-5t/uniform/adaml25e-4/shared/normlast}{0.000}
\pndef{e13/cifar100-5t/uniform/adaml25e-4/shared/normlastsd}{0.000}
\pndef{e13/cifar100-5t/uniform/adaml25e-4/shared/normsd}{0.000}
\pndef{e13/cifar100-5t/uniform/adaml25e-4/shared/probe}{65.6}
\pndef{e13/cifar100-5t/uniform/adaml25e-4/shared/probesd}{0.3}
\pndef{e13/cifar100-5t/uniform/adaml25e-4/shared/seeds}{38.8, 37.3, 35.9, 33.6, 33.7}
\pndef{e13/cifar100-5t/uniform/adamw0.05/shared/acc}{43.1}
\pndef{e13/cifar100-5t/uniform/adamw0.05/shared/accsd}{2.9}
\pndef{e13/cifar100-5t/uniform/adamw0.05/shared/drop}{51.4}
\pndef{e13/cifar100-5t/uniform/adamw0.05/shared/dropsd}{3.7}
\pndef{e13/cifar100-5t/uniform/adamw0.05/shared/jl}{84.3}
\pndef{e13/cifar100-5t/uniform/adamw0.05/shared/jlsd}{0.6}
\pndef{e13/cifar100-5t/uniform/adamw0.05/shared/n}{5}
\pndef{e13/cifar100-5t/uniform/adamw0.05/shared/norm}{0.988}
\pndef{e13/cifar100-5t/uniform/adamw0.05/shared/normlast}{0.995}
\pndef{e13/cifar100-5t/uniform/adamw0.05/shared/normlastsd}{0.000}
\pndef{e13/cifar100-5t/uniform/adamw0.05/shared/normsd}{0.000}
\pndef{e13/cifar100-5t/uniform/adamw0.05/shared/probe}{74.3}
\pndef{e13/cifar100-5t/uniform/adamw0.05/shared/probesd}{0.7}
\pndef{e13/cifar100-5t/uniform/adamw0.05/shared/seeds}{46.5, 42.3, 45.7, 39.7, 41.4}
\pndef{e13/cifar100-5t/uniform/sgd1e-4/shared/acc}{52.5}
\pndef{e13/cifar100-5t/uniform/sgd1e-4/shared/accsd}{1.0}
\pndef{e13/cifar100-5t/uniform/sgd1e-4/shared/drop}{34.7}
\pndef{e13/cifar100-5t/uniform/sgd1e-4/shared/dropsd}{1.0}
\pndef{e13/cifar100-5t/uniform/sgd1e-4/shared/jl}{80.3}
\pndef{e13/cifar100-5t/uniform/sgd1e-4/shared/jlsd}{0.7}
\pndef{e13/cifar100-5t/uniform/sgd1e-4/shared/n}{5}
\pndef{e13/cifar100-5t/uniform/sgd1e-4/shared/norm}{0.989}
\pndef{e13/cifar100-5t/uniform/sgd1e-4/shared/normlast}{0.996}
\pndef{e13/cifar100-5t/uniform/sgd1e-4/shared/normlastsd}{0.000}
\pndef{e13/cifar100-5t/uniform/sgd1e-4/shared/normsd}{0.000}
\pndef{e13/cifar100-5t/uniform/sgd1e-4/shared/probe}{70.5}
\pndef{e13/cifar100-5t/uniform/sgd1e-4/shared/probesd}{1.2}
\pndef{e13/cifar100-5t/uniform/sgd1e-4/shared/seeds}{51.1, 52.6, 52.7, 54.0, 52.3}
\pndef{e13d/cifar10-5t/der/shared/adaml21e-4-vs-adam0/acc/ci}{[$-$1.1, 0.0]}
\pndef{e13d/cifar10-5t/der/shared/adaml21e-4-vs-adam0/acc/diff}{$-$0.5}
\pndef{e13d/cifar10-5t/der/shared/adaml21e-4-vs-adam0/acc/hw}{0.6}
\pndef{e13d/cifar10-5t/der/shared/adaml21e-4-vs-adam0/acc/n}{3}
\pndef{e13d/cifar10-5t/der/shared/adaml21e-4-vs-adam0/acc/p}{0.059}
\pndef{e13d/cifar10-5t/der/shared/adaml21e-4-vs-adam0/acc/wins}{0/3}
\pndef{e13d/cifar10-5t/der/shared/adaml21e-4-vs-adam0/probe/ci}{[$-$0.2, $+$1.3]}
\pndef{e13d/cifar10-5t/der/shared/adaml21e-4-vs-adam0/probe/diff}{$+$0.5}
\pndef{e13d/cifar10-5t/der/shared/adaml21e-4-vs-adam0/probe/hw}{0.8}
\pndef{e13d/cifar10-5t/der/shared/adaml21e-4-vs-adam0/probe/n}{3}
\pndef{e13d/cifar10-5t/der/shared/adaml21e-4-vs-adam0/probe/p}{0.095}
\pndef{e13d/cifar10-5t/der/shared/adaml21e-4-vs-adam0/probe/wins}{3/3}
\pndef{e13d/cifar10-5t/der/shared/adaml21e-4-vs-adaml25e-4/acc/ci}{[$+$2.7, $+$3.4]}
\pndef{e13d/cifar10-5t/der/shared/adaml21e-4-vs-adaml25e-4/acc/diff}{$+$3.1}
\pndef{e13d/cifar10-5t/der/shared/adaml21e-4-vs-adaml25e-4/acc/hw}{0.4}
\pndef{e13d/cifar10-5t/der/shared/adaml21e-4-vs-adaml25e-4/acc/n}{3}
\pndef{e13d/cifar10-5t/der/shared/adaml21e-4-vs-adaml25e-4/acc/p}{$<$0.001}
\pndef{e13d/cifar10-5t/der/shared/adaml21e-4-vs-adaml25e-4/acc/wins}{3/3}
\pndef{e13d/cifar10-5t/der/shared/adaml21e-4-vs-adaml25e-4/probe/ci}{[$+$1.2, $+$2.3]}
\pndef{e13d/cifar10-5t/der/shared/adaml21e-4-vs-adaml25e-4/probe/diff}{$+$1.7}
\pndef{e13d/cifar10-5t/der/shared/adaml21e-4-vs-adaml25e-4/probe/hw}{0.6}
\pndef{e13d/cifar10-5t/der/shared/adaml21e-4-vs-adaml25e-4/probe/n}{3}
\pndef{e13d/cifar10-5t/der/shared/adaml21e-4-vs-adaml25e-4/probe/p}{0.005}
\pndef{e13d/cifar10-5t/der/shared/adaml21e-4-vs-adaml25e-4/probe/wins}{3/3}
\pndef{e13d/cifar10-5t/der/shared/adaml21e-4-vs-adamw0.05/acc/ci}{[$-$1.7, $+$0.5]}
\pndef{e13d/cifar10-5t/der/shared/adaml21e-4-vs-adamw0.05/acc/diff}{$-$0.6}
\pndef{e13d/cifar10-5t/der/shared/adaml21e-4-vs-adamw0.05/acc/hw}{1.1}
\pndef{e13d/cifar10-5t/der/shared/adaml21e-4-vs-adamw0.05/acc/n}{3}
\pndef{e13d/cifar10-5t/der/shared/adaml21e-4-vs-adamw0.05/acc/p}{0.158}
\pndef{e13d/cifar10-5t/der/shared/adaml21e-4-vs-adamw0.05/acc/wins}{0/3}
\pndef{e13d/cifar10-5t/der/shared/adaml21e-4-vs-adamw0.05/probe/ci}{[$-$0.2, $+$1.0]}
\pndef{e13d/cifar10-5t/der/shared/adaml21e-4-vs-adamw0.05/probe/diff}{$+$0.4}
\pndef{e13d/cifar10-5t/der/shared/adaml21e-4-vs-adamw0.05/probe/hw}{0.6}
\pndef{e13d/cifar10-5t/der/shared/adaml21e-4-vs-adamw0.05/probe/n}{3}
\pndef{e13d/cifar10-5t/der/shared/adaml21e-4-vs-adamw0.05/probe/p}{0.086}
\pndef{e13d/cifar10-5t/der/shared/adaml21e-4-vs-adamw0.05/probe/wins}{3/3}
\pndef{e13d/cifar10-5t/der/shared/adaml21e-4-vs-sgd1e-4/acc/ci}{[$-$1.4, $+$2.3]}
\pndef{e13d/cifar10-5t/der/shared/adaml21e-4-vs-sgd1e-4/acc/diff}{$+$0.5}
\pndef{e13d/cifar10-5t/der/shared/adaml21e-4-vs-sgd1e-4/acc/hw}{1.9}
\pndef{e13d/cifar10-5t/der/shared/adaml21e-4-vs-sgd1e-4/acc/n}{3}
\pndef{e13d/cifar10-5t/der/shared/adaml21e-4-vs-sgd1e-4/acc/p}{0.397}
\pndef{e13d/cifar10-5t/der/shared/adaml21e-4-vs-sgd1e-4/acc/wins}{3/3}
\pndef{e13d/cifar10-5t/der/shared/adaml21e-4-vs-sgd1e-4/probe/ci}{[$+$1.0, $+$3.2]}
\pndef{e13d/cifar10-5t/der/shared/adaml21e-4-vs-sgd1e-4/probe/diff}{$+$2.1}
\pndef{e13d/cifar10-5t/der/shared/adaml21e-4-vs-sgd1e-4/probe/hw}{1.1}
\pndef{e13d/cifar10-5t/der/shared/adaml21e-4-vs-sgd1e-4/probe/n}{3}
\pndef{e13d/cifar10-5t/der/shared/adaml21e-4-vs-sgd1e-4/probe/p}{0.014}
\pndef{e13d/cifar10-5t/der/shared/adaml21e-4-vs-sgd1e-4/probe/wins}{3/3}
\pndef{e13d/cifar10-5t/der/shared/adaml25e-4-vs-adam0/acc/ci}{[$-$3.9, $-$3.3]}
\pndef{e13d/cifar10-5t/der/shared/adaml25e-4-vs-adam0/acc/diff}{$-$3.6}
\pndef{e13d/cifar10-5t/der/shared/adaml25e-4-vs-adam0/acc/hw}{0.3}
\pndef{e13d/cifar10-5t/der/shared/adaml25e-4-vs-adam0/acc/n}{3}
\pndef{e13d/cifar10-5t/der/shared/adaml25e-4-vs-adam0/acc/p}{$<$0.001}
\pndef{e13d/cifar10-5t/der/shared/adaml25e-4-vs-adam0/acc/wins}{0/3}
\pndef{e13d/cifar10-5t/der/shared/adaml25e-4-vs-adam0/probe/ci}{[$-$1.7, $-$0.7]}
\pndef{e13d/cifar10-5t/der/shared/adaml25e-4-vs-adam0/probe/diff}{$-$1.2}
\pndef{e13d/cifar10-5t/der/shared/adaml25e-4-vs-adam0/probe/hw}{0.5}
\pndef{e13d/cifar10-5t/der/shared/adaml25e-4-vs-adam0/probe/n}{3}
\pndef{e13d/cifar10-5t/der/shared/adaml25e-4-vs-adam0/probe/p}{0.010}
\pndef{e13d/cifar10-5t/der/shared/adaml25e-4-vs-adam0/probe/wins}{0/3}
\pndef{e13d/cifar10-5t/der/shared/adaml25e-4-vs-adaml21e-4/acc/ci}{[$-$3.4, $-$2.7]}
\pndef{e13d/cifar10-5t/der/shared/adaml25e-4-vs-adaml21e-4/acc/diff}{$-$3.1}
\pndef{e13d/cifar10-5t/der/shared/adaml25e-4-vs-adaml21e-4/acc/hw}{0.4}
\pndef{e13d/cifar10-5t/der/shared/adaml25e-4-vs-adaml21e-4/acc/n}{3}
\pndef{e13d/cifar10-5t/der/shared/adaml25e-4-vs-adaml21e-4/acc/p}{$<$0.001}
\pndef{e13d/cifar10-5t/der/shared/adaml25e-4-vs-adaml21e-4/acc/wins}{0/3}
\pndef{e13d/cifar10-5t/der/shared/adaml25e-4-vs-adaml21e-4/probe/ci}{[$-$2.3, $-$1.2]}
\pndef{e13d/cifar10-5t/der/shared/adaml25e-4-vs-adaml21e-4/probe/diff}{$-$1.7}
\pndef{e13d/cifar10-5t/der/shared/adaml25e-4-vs-adaml21e-4/probe/hw}{0.6}
\pndef{e13d/cifar10-5t/der/shared/adaml25e-4-vs-adaml21e-4/probe/n}{3}
\pndef{e13d/cifar10-5t/der/shared/adaml25e-4-vs-adaml21e-4/probe/p}{0.005}
\pndef{e13d/cifar10-5t/der/shared/adaml25e-4-vs-adaml21e-4/probe/wins}{0/3}
\pndef{e13d/cifar10-5t/der/shared/adaml25e-4-vs-adamw0.05/acc/ci}{[$-$4.4, $-$2.8]}
\pndef{e13d/cifar10-5t/der/shared/adaml25e-4-vs-adamw0.05/acc/diff}{$-$3.6}
\pndef{e13d/cifar10-5t/der/shared/adaml25e-4-vs-adamw0.05/acc/hw}{0.8}
\pndef{e13d/cifar10-5t/der/shared/adaml25e-4-vs-adamw0.05/acc/n}{3}
\pndef{e13d/cifar10-5t/der/shared/adaml25e-4-vs-adamw0.05/acc/p}{0.003}
\pndef{e13d/cifar10-5t/der/shared/adaml25e-4-vs-adamw0.05/acc/wins}{0/3}
\pndef{e13d/cifar10-5t/der/shared/adaml25e-4-vs-adamw0.05/probe/ci}{[$-$2.4, $-$0.2]}
\pndef{e13d/cifar10-5t/der/shared/adaml25e-4-vs-adamw0.05/probe/diff}{$-$1.3}
\pndef{e13d/cifar10-5t/der/shared/adaml25e-4-vs-adamw0.05/probe/hw}{1.1}
\pndef{e13d/cifar10-5t/der/shared/adaml25e-4-vs-adamw0.05/probe/n}{3}
\pndef{e13d/cifar10-5t/der/shared/adaml25e-4-vs-adamw0.05/probe/p}{0.038}
\pndef{e13d/cifar10-5t/der/shared/adaml25e-4-vs-adamw0.05/probe/wins}{0/3}
\pndef{e13d/cifar10-5t/der/shared/adaml25e-4-vs-sgd1e-4/acc/ci}{[$-$4.2, $-$1.0]}
\pndef{e13d/cifar10-5t/der/shared/adaml25e-4-vs-sgd1e-4/acc/diff}{$-$2.6}
\pndef{e13d/cifar10-5t/der/shared/adaml25e-4-vs-sgd1e-4/acc/hw}{1.6}
\pndef{e13d/cifar10-5t/der/shared/adaml25e-4-vs-sgd1e-4/acc/n}{3}
\pndef{e13d/cifar10-5t/der/shared/adaml25e-4-vs-sgd1e-4/acc/p}{0.021}
\pndef{e13d/cifar10-5t/der/shared/adaml25e-4-vs-sgd1e-4/acc/wins}{0/3}
\pndef{e13d/cifar10-5t/der/shared/adaml25e-4-vs-sgd1e-4/probe/ci}{[$-$1.2, $+$1.9]}
\pndef{e13d/cifar10-5t/der/shared/adaml25e-4-vs-sgd1e-4/probe/diff}{$+$0.4}
\pndef{e13d/cifar10-5t/der/shared/adaml25e-4-vs-sgd1e-4/probe/hw}{1.6}
\pndef{e13d/cifar10-5t/der/shared/adaml25e-4-vs-sgd1e-4/probe/n}{3}
\pndef{e13d/cifar10-5t/der/shared/adaml25e-4-vs-sgd1e-4/probe/p}{0.444}
\pndef{e13d/cifar10-5t/der/shared/adaml25e-4-vs-sgd1e-4/probe/wins}{2/3}
\pndef{e13d/cifar10-5t/der/shared/adamw0.05-vs-adam0/acc/ci}{[$-$0.5, $+$0.6]}
\pndef{e13d/cifar10-5t/der/shared/adamw0.05-vs-adam0/acc/diff}{$+$0.1}
\pndef{e13d/cifar10-5t/der/shared/adamw0.05-vs-adam0/acc/hw}{0.5}
\pndef{e13d/cifar10-5t/der/shared/adamw0.05-vs-adam0/acc/n}{3}
\pndef{e13d/cifar10-5t/der/shared/adamw0.05-vs-adam0/acc/p}{0.731}
\pndef{e13d/cifar10-5t/der/shared/adamw0.05-vs-adam0/acc/wins}{2/3}
\pndef{e13d/cifar10-5t/der/shared/adamw0.05-vs-adam0/probe/ci}{[$-$1.2, $+$1.4]}
\pndef{e13d/cifar10-5t/der/shared/adamw0.05-vs-adam0/probe/diff}{$+$0.1}
\pndef{e13d/cifar10-5t/der/shared/adamw0.05-vs-adam0/probe/hw}{1.3}
\pndef{e13d/cifar10-5t/der/shared/adamw0.05-vs-adam0/probe/n}{3}
\pndef{e13d/cifar10-5t/der/shared/adamw0.05-vs-adam0/probe/p}{0.752}
\pndef{e13d/cifar10-5t/der/shared/adamw0.05-vs-adam0/probe/wins}{2/3}
\pndef{e13d/cifar10-5t/der/shared/adamw0.05-vs-adaml21e-4/acc/ci}{[$-$0.5, $+$1.7]}
\pndef{e13d/cifar10-5t/der/shared/adamw0.05-vs-adaml21e-4/acc/diff}{$+$0.6}
\pndef{e13d/cifar10-5t/der/shared/adamw0.05-vs-adaml21e-4/acc/hw}{1.1}
\pndef{e13d/cifar10-5t/der/shared/adamw0.05-vs-adaml21e-4/acc/n}{3}
\pndef{e13d/cifar10-5t/der/shared/adamw0.05-vs-adaml21e-4/acc/p}{0.158}
\pndef{e13d/cifar10-5t/der/shared/adamw0.05-vs-adaml21e-4/acc/wins}{3/3}
\pndef{e13d/cifar10-5t/der/shared/adamw0.05-vs-adaml21e-4/probe/ci}{[$-$1.0, $+$0.2]}
\pndef{e13d/cifar10-5t/der/shared/adamw0.05-vs-adaml21e-4/probe/diff}{$-$0.4}
\pndef{e13d/cifar10-5t/der/shared/adamw0.05-vs-adaml21e-4/probe/hw}{0.6}
\pndef{e13d/cifar10-5t/der/shared/adamw0.05-vs-adaml21e-4/probe/n}{3}
\pndef{e13d/cifar10-5t/der/shared/adamw0.05-vs-adaml21e-4/probe/p}{0.086}
\pndef{e13d/cifar10-5t/der/shared/adamw0.05-vs-adaml21e-4/probe/wins}{0/3}
\pndef{e13d/cifar10-5t/der/shared/adamw0.05-vs-adaml25e-4/acc/ci}{[$+$2.8, $+$4.4]}
\pndef{e13d/cifar10-5t/der/shared/adamw0.05-vs-adaml25e-4/acc/diff}{$+$3.6}
\pndef{e13d/cifar10-5t/der/shared/adamw0.05-vs-adaml25e-4/acc/hw}{0.8}
\pndef{e13d/cifar10-5t/der/shared/adamw0.05-vs-adaml25e-4/acc/n}{3}
\pndef{e13d/cifar10-5t/der/shared/adamw0.05-vs-adaml25e-4/acc/p}{0.003}
\pndef{e13d/cifar10-5t/der/shared/adamw0.05-vs-adaml25e-4/acc/wins}{3/3}
\pndef{e13d/cifar10-5t/der/shared/adamw0.05-vs-adaml25e-4/probe/ci}{[$+$0.2, $+$2.4]}
\pndef{e13d/cifar10-5t/der/shared/adamw0.05-vs-adaml25e-4/probe/diff}{$+$1.3}
\pndef{e13d/cifar10-5t/der/shared/adamw0.05-vs-adaml25e-4/probe/hw}{1.1}
\pndef{e13d/cifar10-5t/der/shared/adamw0.05-vs-adaml25e-4/probe/n}{3}
\pndef{e13d/cifar10-5t/der/shared/adamw0.05-vs-adaml25e-4/probe/p}{0.038}
\pndef{e13d/cifar10-5t/der/shared/adamw0.05-vs-adaml25e-4/probe/wins}{3/3}
\pndef{e13d/cifar10-5t/der/shared/adamw0.05-vs-sgd1e-4/acc/ci}{[$+$0.2, $+$1.9]}
\pndef{e13d/cifar10-5t/der/shared/adamw0.05-vs-sgd1e-4/acc/diff}{$+$1.0}
\pndef{e13d/cifar10-5t/der/shared/adamw0.05-vs-sgd1e-4/acc/hw}{0.9}
\pndef{e13d/cifar10-5t/der/shared/adamw0.05-vs-sgd1e-4/acc/n}{3}
\pndef{e13d/cifar10-5t/der/shared/adamw0.05-vs-sgd1e-4/acc/p}{0.035}
\pndef{e13d/cifar10-5t/der/shared/adamw0.05-vs-sgd1e-4/acc/wins}{3/3}
\pndef{e13d/cifar10-5t/der/shared/adamw0.05-vs-sgd1e-4/probe/ci}{[$+$1.0, $+$2.3]}
\pndef{e13d/cifar10-5t/der/shared/adamw0.05-vs-sgd1e-4/probe/diff}{$+$1.7}
\pndef{e13d/cifar10-5t/der/shared/adamw0.05-vs-sgd1e-4/probe/hw}{0.6}
\pndef{e13d/cifar10-5t/der/shared/adamw0.05-vs-sgd1e-4/probe/n}{3}
\pndef{e13d/cifar10-5t/der/shared/adamw0.05-vs-sgd1e-4/probe/p}{0.008}
\pndef{e13d/cifar10-5t/der/shared/adamw0.05-vs-sgd1e-4/probe/wins}{3/3}
\pndef{e13d/cifar10-5t/er/shared/adaml21e-4-vs-adam0/acc/ci}{[$-$1.5, $+$0.8]}
\pndef{e13d/cifar10-5t/er/shared/adaml21e-4-vs-adam0/acc/diff}{$-$0.4}
\pndef{e13d/cifar10-5t/er/shared/adaml21e-4-vs-adam0/acc/hw}{1.1}
\pndef{e13d/cifar10-5t/er/shared/adaml21e-4-vs-adam0/acc/n}{3}
\pndef{e13d/cifar10-5t/er/shared/adaml21e-4-vs-adam0/acc/p}{0.312}
\pndef{e13d/cifar10-5t/er/shared/adaml21e-4-vs-adam0/acc/wins}{1/3}
\pndef{e13d/cifar10-5t/er/shared/adaml21e-4-vs-adam0/probe/ci}{[$+$0.1, $+$1.0]}
\pndef{e13d/cifar10-5t/er/shared/adaml21e-4-vs-adam0/probe/diff}{$+$0.5}
\pndef{e13d/cifar10-5t/er/shared/adaml21e-4-vs-adam0/probe/hw}{0.4}
\pndef{e13d/cifar10-5t/er/shared/adaml21e-4-vs-adam0/probe/n}{3}
\pndef{e13d/cifar10-5t/er/shared/adaml21e-4-vs-adam0/probe/p}{0.030}
\pndef{e13d/cifar10-5t/er/shared/adaml21e-4-vs-adam0/probe/wins}{3/3}
\pndef{e13d/cifar10-5t/er/shared/adaml21e-4-vs-adaml25e-4/acc/ci}{[$+$1.4, $+$2.5]}
\pndef{e13d/cifar10-5t/er/shared/adaml21e-4-vs-adaml25e-4/acc/diff}{$+$1.9}
\pndef{e13d/cifar10-5t/er/shared/adaml21e-4-vs-adaml25e-4/acc/hw}{0.6}
\pndef{e13d/cifar10-5t/er/shared/adaml21e-4-vs-adaml25e-4/acc/n}{3}
\pndef{e13d/cifar10-5t/er/shared/adaml21e-4-vs-adaml25e-4/acc/p}{0.005}
\pndef{e13d/cifar10-5t/er/shared/adaml21e-4-vs-adaml25e-4/acc/wins}{3/3}
\pndef{e13d/cifar10-5t/er/shared/adaml21e-4-vs-adaml25e-4/probe/ci}{[$+$0.8, $+$2.3]}
\pndef{e13d/cifar10-5t/er/shared/adaml21e-4-vs-adaml25e-4/probe/diff}{$+$1.6}
\pndef{e13d/cifar10-5t/er/shared/adaml21e-4-vs-adaml25e-4/probe/hw}{0.8}
\pndef{e13d/cifar10-5t/er/shared/adaml21e-4-vs-adaml25e-4/probe/n}{3}
\pndef{e13d/cifar10-5t/er/shared/adaml21e-4-vs-adaml25e-4/probe/p}{0.013}
\pndef{e13d/cifar10-5t/er/shared/adaml21e-4-vs-adaml25e-4/probe/wins}{3/3}
\pndef{e13d/cifar10-5t/er/shared/adaml21e-4-vs-adamw0.05/acc/ci}{[$-$1.4, $+$0.6]}
\pndef{e13d/cifar10-5t/er/shared/adaml21e-4-vs-adamw0.05/acc/diff}{$-$0.4}
\pndef{e13d/cifar10-5t/er/shared/adaml21e-4-vs-adamw0.05/acc/hw}{1.0}
\pndef{e13d/cifar10-5t/er/shared/adaml21e-4-vs-adamw0.05/acc/n}{3}
\pndef{e13d/cifar10-5t/er/shared/adaml21e-4-vs-adamw0.05/acc/p}{0.217}
\pndef{e13d/cifar10-5t/er/shared/adaml21e-4-vs-adamw0.05/acc/wins}{0/3}
\pndef{e13d/cifar10-5t/er/shared/adaml21e-4-vs-adamw0.05/probe/ci}{[$+$0.1, $+$0.9]}
\pndef{e13d/cifar10-5t/er/shared/adaml21e-4-vs-adamw0.05/probe/diff}{$+$0.5}
\pndef{e13d/cifar10-5t/er/shared/adaml21e-4-vs-adamw0.05/probe/hw}{0.4}
\pndef{e13d/cifar10-5t/er/shared/adaml21e-4-vs-adamw0.05/probe/n}{3}
\pndef{e13d/cifar10-5t/er/shared/adaml21e-4-vs-adamw0.05/probe/p}{0.039}
\pndef{e13d/cifar10-5t/er/shared/adaml21e-4-vs-adamw0.05/probe/wins}{3/3}
\pndef{e13d/cifar10-5t/er/shared/adaml21e-4-vs-sgd1e-4/acc/ci}{[$-$2.0, $+$1.9]}
\pndef{e13d/cifar10-5t/er/shared/adaml21e-4-vs-sgd1e-4/acc/diff}{$-$0.1}
\pndef{e13d/cifar10-5t/er/shared/adaml21e-4-vs-sgd1e-4/acc/hw}{1.9}
\pndef{e13d/cifar10-5t/er/shared/adaml21e-4-vs-sgd1e-4/acc/n}{3}
\pndef{e13d/cifar10-5t/er/shared/adaml21e-4-vs-sgd1e-4/acc/p}{0.917}
\pndef{e13d/cifar10-5t/er/shared/adaml21e-4-vs-sgd1e-4/acc/wins}{2/3}
\pndef{e13d/cifar10-5t/er/shared/adaml21e-4-vs-sgd1e-4/probe/ci}{[$+$1.0, $+$2.4]}
\pndef{e13d/cifar10-5t/er/shared/adaml21e-4-vs-sgd1e-4/probe/diff}{$+$1.7}
\pndef{e13d/cifar10-5t/er/shared/adaml21e-4-vs-sgd1e-4/probe/hw}{0.7}
\pndef{e13d/cifar10-5t/er/shared/adaml21e-4-vs-sgd1e-4/probe/n}{3}
\pndef{e13d/cifar10-5t/er/shared/adaml21e-4-vs-sgd1e-4/probe/p}{0.009}
\pndef{e13d/cifar10-5t/er/shared/adaml21e-4-vs-sgd1e-4/probe/wins}{3/3}
\pndef{e13d/cifar10-5t/er/shared/adaml25e-4-vs-adam0/acc/ci}{[$-$3.5, $-$1.1]}
\pndef{e13d/cifar10-5t/er/shared/adaml25e-4-vs-adam0/acc/diff}{$-$2.3}
\pndef{e13d/cifar10-5t/er/shared/adaml25e-4-vs-adam0/acc/hw}{1.2}
\pndef{e13d/cifar10-5t/er/shared/adaml25e-4-vs-adam0/acc/n}{3}
\pndef{e13d/cifar10-5t/er/shared/adaml25e-4-vs-adam0/acc/p}{0.014}
\pndef{e13d/cifar10-5t/er/shared/adaml25e-4-vs-adam0/acc/wins}{0/3}
\pndef{e13d/cifar10-5t/er/shared/adaml25e-4-vs-adam0/probe/ci}{[$-$1.5, $-$0.5]}
\pndef{e13d/cifar10-5t/er/shared/adaml25e-4-vs-adam0/probe/diff}{$-$1.0}
\pndef{e13d/cifar10-5t/er/shared/adaml25e-4-vs-adam0/probe/hw}{0.5}
\pndef{e13d/cifar10-5t/er/shared/adaml25e-4-vs-adam0/probe/n}{3}
\pndef{e13d/cifar10-5t/er/shared/adaml25e-4-vs-adam0/probe/p}{0.013}
\pndef{e13d/cifar10-5t/er/shared/adaml25e-4-vs-adam0/probe/wins}{0/3}
\pndef{e13d/cifar10-5t/er/shared/adaml25e-4-vs-adaml21e-4/acc/ci}{[$-$2.5, $-$1.4]}
\pndef{e13d/cifar10-5t/er/shared/adaml25e-4-vs-adaml21e-4/acc/diff}{$-$1.9}
\pndef{e13d/cifar10-5t/er/shared/adaml25e-4-vs-adaml21e-4/acc/hw}{0.6}
\pndef{e13d/cifar10-5t/er/shared/adaml25e-4-vs-adaml21e-4/acc/n}{3}
\pndef{e13d/cifar10-5t/er/shared/adaml25e-4-vs-adaml21e-4/acc/p}{0.005}
\pndef{e13d/cifar10-5t/er/shared/adaml25e-4-vs-adaml21e-4/acc/wins}{0/3}
\pndef{e13d/cifar10-5t/er/shared/adaml25e-4-vs-adaml21e-4/probe/ci}{[$-$2.3, $-$0.8]}
\pndef{e13d/cifar10-5t/er/shared/adaml25e-4-vs-adaml21e-4/probe/diff}{$-$1.6}
\pndef{e13d/cifar10-5t/er/shared/adaml25e-4-vs-adaml21e-4/probe/hw}{0.8}
\pndef{e13d/cifar10-5t/er/shared/adaml25e-4-vs-adaml21e-4/probe/n}{3}
\pndef{e13d/cifar10-5t/er/shared/adaml25e-4-vs-adaml21e-4/probe/p}{0.013}
\pndef{e13d/cifar10-5t/er/shared/adaml25e-4-vs-adaml21e-4/probe/wins}{0/3}
\pndef{e13d/cifar10-5t/er/shared/adaml25e-4-vs-adamw0.05/acc/ci}{[$-$3.3, $-$1.4]}
\pndef{e13d/cifar10-5t/er/shared/adaml25e-4-vs-adamw0.05/acc/diff}{$-$2.4}
\pndef{e13d/cifar10-5t/er/shared/adaml25e-4-vs-adamw0.05/acc/hw}{0.9}
\pndef{e13d/cifar10-5t/er/shared/adaml25e-4-vs-adamw0.05/acc/n}{3}
\pndef{e13d/cifar10-5t/er/shared/adaml25e-4-vs-adamw0.05/acc/p}{0.008}
\pndef{e13d/cifar10-5t/er/shared/adaml25e-4-vs-adamw0.05/acc/wins}{0/3}
\pndef{e13d/cifar10-5t/er/shared/adaml25e-4-vs-adamw0.05/probe/ci}{[$-$1.5, $-$0.7]}
\pndef{e13d/cifar10-5t/er/shared/adaml25e-4-vs-adamw0.05/probe/diff}{$-$1.1}
\pndef{e13d/cifar10-5t/er/shared/adaml25e-4-vs-adamw0.05/probe/hw}{0.4}
\pndef{e13d/cifar10-5t/er/shared/adaml25e-4-vs-adamw0.05/probe/n}{3}
\pndef{e13d/cifar10-5t/er/shared/adaml25e-4-vs-adamw0.05/probe/p}{0.007}
\pndef{e13d/cifar10-5t/er/shared/adaml25e-4-vs-adamw0.05/probe/wins}{0/3}
\pndef{e13d/cifar10-5t/er/shared/adaml25e-4-vs-sgd1e-4/acc/ci}{[$-$3.9, $-$0.1]}
\pndef{e13d/cifar10-5t/er/shared/adaml25e-4-vs-sgd1e-4/acc/diff}{$-$2.0}
\pndef{e13d/cifar10-5t/er/shared/adaml25e-4-vs-sgd1e-4/acc/hw}{1.9}
\pndef{e13d/cifar10-5t/er/shared/adaml25e-4-vs-sgd1e-4/acc/n}{3}
\pndef{e13d/cifar10-5t/er/shared/adaml25e-4-vs-sgd1e-4/acc/p}{0.046}
\pndef{e13d/cifar10-5t/er/shared/adaml25e-4-vs-sgd1e-4/acc/wins}{0/3}
\pndef{e13d/cifar10-5t/er/shared/adaml25e-4-vs-sgd1e-4/probe/ci}{[$-$0.5, $+$0.8]}
\pndef{e13d/cifar10-5t/er/shared/adaml25e-4-vs-sgd1e-4/probe/diff}{$+$0.1}
\pndef{e13d/cifar10-5t/er/shared/adaml25e-4-vs-sgd1e-4/probe/hw}{0.7}
\pndef{e13d/cifar10-5t/er/shared/adaml25e-4-vs-sgd1e-4/probe/n}{3}
\pndef{e13d/cifar10-5t/er/shared/adaml25e-4-vs-sgd1e-4/probe/p}{0.443}
\pndef{e13d/cifar10-5t/er/shared/adaml25e-4-vs-sgd1e-4/probe/wins}{2/3}
\pndef{e13d/cifar10-5t/er/shared/adamw0.05-vs-adam0/acc/ci}{[$-$0.2, $+$0.4]}
\pndef{e13d/cifar10-5t/er/shared/adamw0.05-vs-adam0/acc/diff}{$+$0.1}
\pndef{e13d/cifar10-5t/er/shared/adamw0.05-vs-adam0/acc/hw}{0.3}
\pndef{e13d/cifar10-5t/er/shared/adamw0.05-vs-adam0/acc/n}{3}
\pndef{e13d/cifar10-5t/er/shared/adamw0.05-vs-adam0/acc/p}{0.423}
\pndef{e13d/cifar10-5t/er/shared/adamw0.05-vs-adam0/acc/wins}{2/3}
\pndef{e13d/cifar10-5t/er/shared/adamw0.05-vs-adam0/probe/ci}{[$-$0.1, $+$0.2]}
\pndef{e13d/cifar10-5t/er/shared/adamw0.05-vs-adam0/probe/diff}{$+$0.1}
\pndef{e13d/cifar10-5t/er/shared/adamw0.05-vs-adam0/probe/hw}{0.2}
\pndef{e13d/cifar10-5t/er/shared/adamw0.05-vs-adam0/probe/n}{3}
\pndef{e13d/cifar10-5t/er/shared/adamw0.05-vs-adam0/probe/p}{0.197}
\pndef{e13d/cifar10-5t/er/shared/adamw0.05-vs-adam0/probe/wins}{2/3}
\pndef{e13d/cifar10-5t/er/shared/adamw0.05-vs-adaml21e-4/acc/ci}{[$-$0.6, $+$1.4]}
\pndef{e13d/cifar10-5t/er/shared/adamw0.05-vs-adaml21e-4/acc/diff}{$+$0.4}
\pndef{e13d/cifar10-5t/er/shared/adamw0.05-vs-adaml21e-4/acc/hw}{1.0}
\pndef{e13d/cifar10-5t/er/shared/adamw0.05-vs-adaml21e-4/acc/n}{3}
\pndef{e13d/cifar10-5t/er/shared/adamw0.05-vs-adaml21e-4/acc/p}{0.217}
\pndef{e13d/cifar10-5t/er/shared/adamw0.05-vs-adaml21e-4/acc/wins}{3/3}
\pndef{e13d/cifar10-5t/er/shared/adamw0.05-vs-adaml21e-4/probe/ci}{[$-$0.9, $-$0.1]}
\pndef{e13d/cifar10-5t/er/shared/adamw0.05-vs-adaml21e-4/probe/diff}{$-$0.5}
\pndef{e13d/cifar10-5t/er/shared/adamw0.05-vs-adaml21e-4/probe/hw}{0.4}
\pndef{e13d/cifar10-5t/er/shared/adamw0.05-vs-adaml21e-4/probe/n}{3}
\pndef{e13d/cifar10-5t/er/shared/adamw0.05-vs-adaml21e-4/probe/p}{0.039}
\pndef{e13d/cifar10-5t/er/shared/adamw0.05-vs-adaml21e-4/probe/wins}{0/3}
\pndef{e13d/cifar10-5t/er/shared/adamw0.05-vs-adaml25e-4/acc/ci}{[$+$1.4, $+$3.3]}
\pndef{e13d/cifar10-5t/er/shared/adamw0.05-vs-adaml25e-4/acc/diff}{$+$2.4}
\pndef{e13d/cifar10-5t/er/shared/adamw0.05-vs-adaml25e-4/acc/hw}{0.9}
\pndef{e13d/cifar10-5t/er/shared/adamw0.05-vs-adaml25e-4/acc/n}{3}
\pndef{e13d/cifar10-5t/er/shared/adamw0.05-vs-adaml25e-4/acc/p}{0.008}
\pndef{e13d/cifar10-5t/er/shared/adamw0.05-vs-adaml25e-4/acc/wins}{3/3}
\pndef{e13d/cifar10-5t/er/shared/adamw0.05-vs-adaml25e-4/probe/ci}{[$+$0.7, $+$1.5]}
\pndef{e13d/cifar10-5t/er/shared/adamw0.05-vs-adaml25e-4/probe/diff}{$+$1.1}
\pndef{e13d/cifar10-5t/er/shared/adamw0.05-vs-adaml25e-4/probe/hw}{0.4}
\pndef{e13d/cifar10-5t/er/shared/adamw0.05-vs-adaml25e-4/probe/n}{3}
\pndef{e13d/cifar10-5t/er/shared/adamw0.05-vs-adaml25e-4/probe/p}{0.007}
\pndef{e13d/cifar10-5t/er/shared/adamw0.05-vs-adaml25e-4/probe/wins}{3/3}
\pndef{e13d/cifar10-5t/er/shared/adamw0.05-vs-sgd1e-4/acc/ci}{[$-$0.6, $+$1.3]}
\pndef{e13d/cifar10-5t/er/shared/adamw0.05-vs-sgd1e-4/acc/diff}{$+$0.4}
\pndef{e13d/cifar10-5t/er/shared/adamw0.05-vs-sgd1e-4/acc/hw}{1.0}
\pndef{e13d/cifar10-5t/er/shared/adamw0.05-vs-sgd1e-4/acc/n}{3}
\pndef{e13d/cifar10-5t/er/shared/adamw0.05-vs-sgd1e-4/acc/p}{0.249}
\pndef{e13d/cifar10-5t/er/shared/adamw0.05-vs-sgd1e-4/acc/wins}{2/3}
\pndef{e13d/cifar10-5t/er/shared/adamw0.05-vs-sgd1e-4/probe/ci}{[$+$0.8, $+$1.7]}
\pndef{e13d/cifar10-5t/er/shared/adamw0.05-vs-sgd1e-4/probe/diff}{$+$1.2}
\pndef{e13d/cifar10-5t/er/shared/adamw0.05-vs-sgd1e-4/probe/hw}{0.5}
\pndef{e13d/cifar10-5t/er/shared/adamw0.05-vs-sgd1e-4/probe/n}{3}
\pndef{e13d/cifar10-5t/er/shared/adamw0.05-vs-sgd1e-4/probe/p}{0.007}
\pndef{e13d/cifar10-5t/er/shared/adamw0.05-vs-sgd1e-4/probe/wins}{3/3}
\pndef{e13d/cifar10-5t/ewcl100/shared/adaml21e-4-vs-adam0/acc/ci}{[$-$24.4, $+$35.5]}
\pndef{e13d/cifar10-5t/ewcl100/shared/adaml21e-4-vs-adam0/acc/diff}{$+$5.6}
\pndef{e13d/cifar10-5t/ewcl100/shared/adaml21e-4-vs-adam0/acc/hw}{29.9}
\pndef{e13d/cifar10-5t/ewcl100/shared/adaml21e-4-vs-adam0/acc/n}{3}
\pndef{e13d/cifar10-5t/ewcl100/shared/adaml21e-4-vs-adam0/acc/p}{0.508}
\pndef{e13d/cifar10-5t/ewcl100/shared/adaml21e-4-vs-adam0/acc/wins}{2/3}
\pndef{e13d/cifar10-5t/ewcl100/shared/adaml21e-4-vs-adam0/probe/ci}{[$-$0.2, $+$1.9]}
\pndef{e13d/cifar10-5t/ewcl100/shared/adaml21e-4-vs-adam0/probe/diff}{$+$0.8}
\pndef{e13d/cifar10-5t/ewcl100/shared/adaml21e-4-vs-adam0/probe/hw}{1.0}
\pndef{e13d/cifar10-5t/ewcl100/shared/adaml21e-4-vs-adam0/probe/n}{3}
\pndef{e13d/cifar10-5t/ewcl100/shared/adaml21e-4-vs-adam0/probe/p}{0.075}
\pndef{e13d/cifar10-5t/ewcl100/shared/adaml21e-4-vs-adam0/probe/wins}{3/3}
\pndef{e13d/cifar10-5t/ewcl100/shared/adaml21e-4-vs-adaml25e-4/acc/ci}{[$-$5.1, $+$6.4]}
\pndef{e13d/cifar10-5t/ewcl100/shared/adaml21e-4-vs-adaml25e-4/acc/diff}{$+$0.6}
\pndef{e13d/cifar10-5t/ewcl100/shared/adaml21e-4-vs-adaml25e-4/acc/hw}{5.7}
\pndef{e13d/cifar10-5t/ewcl100/shared/adaml21e-4-vs-adaml25e-4/acc/n}{3}
\pndef{e13d/cifar10-5t/ewcl100/shared/adaml21e-4-vs-adaml25e-4/acc/p}{0.676}
\pndef{e13d/cifar10-5t/ewcl100/shared/adaml21e-4-vs-adaml25e-4/acc/wins}{2/3}
\pndef{e13d/cifar10-5t/ewcl100/shared/adaml21e-4-vs-adaml25e-4/probe/ci}{[$-$0.4, $+$0.8]}
\pndef{e13d/cifar10-5t/ewcl100/shared/adaml21e-4-vs-adaml25e-4/probe/diff}{$+$0.2}
\pndef{e13d/cifar10-5t/ewcl100/shared/adaml21e-4-vs-adaml25e-4/probe/hw}{0.6}
\pndef{e13d/cifar10-5t/ewcl100/shared/adaml21e-4-vs-adaml25e-4/probe/n}{3}
\pndef{e13d/cifar10-5t/ewcl100/shared/adaml21e-4-vs-adaml25e-4/probe/p}{0.355}
\pndef{e13d/cifar10-5t/ewcl100/shared/adaml21e-4-vs-adaml25e-4/probe/wins}{2/3}
\pndef{e13d/cifar10-5t/ewcl100/shared/adaml21e-4-vs-adamw0.05/acc/ci}{[$-$6.0, $+$11.7]}
\pndef{e13d/cifar10-5t/ewcl100/shared/adaml21e-4-vs-adamw0.05/acc/diff}{$+$2.9}
\pndef{e13d/cifar10-5t/ewcl100/shared/adaml21e-4-vs-adamw0.05/acc/hw}{8.9}
\pndef{e13d/cifar10-5t/ewcl100/shared/adaml21e-4-vs-adamw0.05/acc/n}{3}
\pndef{e13d/cifar10-5t/ewcl100/shared/adaml21e-4-vs-adamw0.05/acc/p}{0.297}
\pndef{e13d/cifar10-5t/ewcl100/shared/adaml21e-4-vs-adamw0.05/acc/wins}{2/3}
\pndef{e13d/cifar10-5t/ewcl100/shared/adaml21e-4-vs-adamw0.05/probe/ci}{[$+$0.5, $+$1.4]}
\pndef{e13d/cifar10-5t/ewcl100/shared/adaml21e-4-vs-adamw0.05/probe/diff}{$+$1.0}
\pndef{e13d/cifar10-5t/ewcl100/shared/adaml21e-4-vs-adamw0.05/probe/hw}{0.5}
\pndef{e13d/cifar10-5t/ewcl100/shared/adaml21e-4-vs-adamw0.05/probe/n}{3}
\pndef{e13d/cifar10-5t/ewcl100/shared/adaml21e-4-vs-adamw0.05/probe/p}{0.013}
\pndef{e13d/cifar10-5t/ewcl100/shared/adaml21e-4-vs-adamw0.05/probe/wins}{3/3}
\pndef{e13d/cifar10-5t/ewcl100/shared/adaml21e-4-vs-sgd1e-4/acc/ci}{[$-$19.6, $-$6.2]}
\pndef{e13d/cifar10-5t/ewcl100/shared/adaml21e-4-vs-sgd1e-4/acc/diff}{$-$12.9}
\pndef{e13d/cifar10-5t/ewcl100/shared/adaml21e-4-vs-sgd1e-4/acc/hw}{6.7}
\pndef{e13d/cifar10-5t/ewcl100/shared/adaml21e-4-vs-sgd1e-4/acc/n}{3}
\pndef{e13d/cifar10-5t/ewcl100/shared/adaml21e-4-vs-sgd1e-4/acc/p}{0.014}
\pndef{e13d/cifar10-5t/ewcl100/shared/adaml21e-4-vs-sgd1e-4/acc/wins}{0/3}
\pndef{e13d/cifar10-5t/ewcl100/shared/adaml21e-4-vs-sgd1e-4/probe/ci}{[$+$3.4, $+$4.2]}
\pndef{e13d/cifar10-5t/ewcl100/shared/adaml21e-4-vs-sgd1e-4/probe/diff}{$+$3.8}
\pndef{e13d/cifar10-5t/ewcl100/shared/adaml21e-4-vs-sgd1e-4/probe/hw}{0.4}
\pndef{e13d/cifar10-5t/ewcl100/shared/adaml21e-4-vs-sgd1e-4/probe/n}{3}
\pndef{e13d/cifar10-5t/ewcl100/shared/adaml21e-4-vs-sgd1e-4/probe/p}{$<$0.001}
\pndef{e13d/cifar10-5t/ewcl100/shared/adaml21e-4-vs-sgd1e-4/probe/wins}{3/3}
\pndef{e13d/cifar10-5t/ewcl100/shared/adaml25e-4-vs-adam0/acc/ci}{[$-$24.6, $+$34.5]}
\pndef{e13d/cifar10-5t/ewcl100/shared/adaml25e-4-vs-adam0/acc/diff}{$+$4.9}
\pndef{e13d/cifar10-5t/ewcl100/shared/adaml25e-4-vs-adam0/acc/hw}{29.6}
\pndef{e13d/cifar10-5t/ewcl100/shared/adaml25e-4-vs-adam0/acc/n}{3}
\pndef{e13d/cifar10-5t/ewcl100/shared/adaml25e-4-vs-adam0/acc/p}{0.548}
\pndef{e13d/cifar10-5t/ewcl100/shared/adaml25e-4-vs-adam0/acc/wins}{2/3}
\pndef{e13d/cifar10-5t/ewcl100/shared/adaml25e-4-vs-adam0/probe/ci}{[$+$0.1, $+$1.2]}
\pndef{e13d/cifar10-5t/ewcl100/shared/adaml25e-4-vs-adam0/probe/diff}{$+$0.7}
\pndef{e13d/cifar10-5t/ewcl100/shared/adaml25e-4-vs-adam0/probe/hw}{0.5}
\pndef{e13d/cifar10-5t/ewcl100/shared/adaml25e-4-vs-adam0/probe/n}{3}
\pndef{e13d/cifar10-5t/ewcl100/shared/adaml25e-4-vs-adam0/probe/p}{0.032}
\pndef{e13d/cifar10-5t/ewcl100/shared/adaml25e-4-vs-adam0/probe/wins}{3/3}
\pndef{e13d/cifar10-5t/ewcl100/shared/adaml25e-4-vs-adaml21e-4/acc/ci}{[$-$6.4, $+$5.1]}
\pndef{e13d/cifar10-5t/ewcl100/shared/adaml25e-4-vs-adaml21e-4/acc/diff}{$-$0.6}
\pndef{e13d/cifar10-5t/ewcl100/shared/adaml25e-4-vs-adaml21e-4/acc/hw}{5.7}
\pndef{e13d/cifar10-5t/ewcl100/shared/adaml25e-4-vs-adaml21e-4/acc/n}{3}
\pndef{e13d/cifar10-5t/ewcl100/shared/adaml25e-4-vs-adaml21e-4/acc/p}{0.676}
\pndef{e13d/cifar10-5t/ewcl100/shared/adaml25e-4-vs-adaml21e-4/acc/wins}{1/3}
\pndef{e13d/cifar10-5t/ewcl100/shared/adaml25e-4-vs-adaml21e-4/probe/ci}{[$-$0.8, $+$0.4]}
\pndef{e13d/cifar10-5t/ewcl100/shared/adaml25e-4-vs-adaml21e-4/probe/diff}{$-$0.2}
\pndef{e13d/cifar10-5t/ewcl100/shared/adaml25e-4-vs-adaml21e-4/probe/hw}{0.6}
\pndef{e13d/cifar10-5t/ewcl100/shared/adaml25e-4-vs-adaml21e-4/probe/n}{3}
\pndef{e13d/cifar10-5t/ewcl100/shared/adaml25e-4-vs-adaml21e-4/probe/p}{0.355}
\pndef{e13d/cifar10-5t/ewcl100/shared/adaml25e-4-vs-adaml21e-4/probe/wins}{1/3}
\pndef{e13d/cifar10-5t/ewcl100/shared/adaml25e-4-vs-adamw0.05/acc/ci}{[$-$7.6, $+$12.1]}
\pndef{e13d/cifar10-5t/ewcl100/shared/adaml25e-4-vs-adamw0.05/acc/diff}{$+$2.2}
\pndef{e13d/cifar10-5t/ewcl100/shared/adaml25e-4-vs-adamw0.05/acc/hw}{9.9}
\pndef{e13d/cifar10-5t/ewcl100/shared/adaml25e-4-vs-adamw0.05/acc/n}{3}
\pndef{e13d/cifar10-5t/ewcl100/shared/adaml25e-4-vs-adamw0.05/acc/p}{0.431}
\pndef{e13d/cifar10-5t/ewcl100/shared/adaml25e-4-vs-adamw0.05/acc/wins}{2/3}
\pndef{e13d/cifar10-5t/ewcl100/shared/adaml25e-4-vs-adamw0.05/probe/ci}{[$+$0.3, $+$1.3]}
\pndef{e13d/cifar10-5t/ewcl100/shared/adaml25e-4-vs-adamw0.05/probe/diff}{$+$0.8}
\pndef{e13d/cifar10-5t/ewcl100/shared/adaml25e-4-vs-adamw0.05/probe/hw}{0.5}
\pndef{e13d/cifar10-5t/ewcl100/shared/adaml25e-4-vs-adamw0.05/probe/n}{3}
\pndef{e13d/cifar10-5t/ewcl100/shared/adaml25e-4-vs-adamw0.05/probe/p}{0.024}
\pndef{e13d/cifar10-5t/ewcl100/shared/adaml25e-4-vs-adamw0.05/probe/wins}{3/3}
\pndef{e13d/cifar10-5t/ewcl100/shared/adaml25e-4-vs-sgd1e-4/acc/ci}{[$-$15.3, $-$11.8]}
\pndef{e13d/cifar10-5t/ewcl100/shared/adaml25e-4-vs-sgd1e-4/acc/diff}{$-$13.6}
\pndef{e13d/cifar10-5t/ewcl100/shared/adaml25e-4-vs-sgd1e-4/acc/hw}{1.7}
\pndef{e13d/cifar10-5t/ewcl100/shared/adaml25e-4-vs-sgd1e-4/acc/n}{3}
\pndef{e13d/cifar10-5t/ewcl100/shared/adaml25e-4-vs-sgd1e-4/acc/p}{$<$0.001}
\pndef{e13d/cifar10-5t/ewcl100/shared/adaml25e-4-vs-sgd1e-4/acc/wins}{0/3}
\pndef{e13d/cifar10-5t/ewcl100/shared/adaml25e-4-vs-sgd1e-4/probe/ci}{[$+$3.2, $+$4.0]}
\pndef{e13d/cifar10-5t/ewcl100/shared/adaml25e-4-vs-sgd1e-4/probe/diff}{$+$3.6}
\pndef{e13d/cifar10-5t/ewcl100/shared/adaml25e-4-vs-sgd1e-4/probe/hw}{0.4}
\pndef{e13d/cifar10-5t/ewcl100/shared/adaml25e-4-vs-sgd1e-4/probe/n}{3}
\pndef{e13d/cifar10-5t/ewcl100/shared/adaml25e-4-vs-sgd1e-4/probe/p}{$<$0.001}
\pndef{e13d/cifar10-5t/ewcl100/shared/adaml25e-4-vs-sgd1e-4/probe/wins}{3/3}
\pndef{e13d/cifar10-5t/ewcl100/shared/adamw0.05-vs-adam0/acc/ci}{[$-$18.4, $+$23.7]}
\pndef{e13d/cifar10-5t/ewcl100/shared/adamw0.05-vs-adam0/acc/diff}{$+$2.7}
\pndef{e13d/cifar10-5t/ewcl100/shared/adamw0.05-vs-adam0/acc/hw}{21.1}
\pndef{e13d/cifar10-5t/ewcl100/shared/adamw0.05-vs-adam0/acc/n}{3}
\pndef{e13d/cifar10-5t/ewcl100/shared/adamw0.05-vs-adam0/acc/p}{0.639}
\pndef{e13d/cifar10-5t/ewcl100/shared/adamw0.05-vs-adam0/acc/wins}{2/3}
\pndef{e13d/cifar10-5t/ewcl100/shared/adamw0.05-vs-adam0/probe/ci}{[$-$1.2, $+$0.9]}
\pndef{e13d/cifar10-5t/ewcl100/shared/adamw0.05-vs-adam0/probe/diff}{$-$0.1}
\pndef{e13d/cifar10-5t/ewcl100/shared/adamw0.05-vs-adam0/probe/hw}{1.1}
\pndef{e13d/cifar10-5t/ewcl100/shared/adamw0.05-vs-adam0/probe/n}{3}
\pndef{e13d/cifar10-5t/ewcl100/shared/adamw0.05-vs-adam0/probe/p}{0.628}
\pndef{e13d/cifar10-5t/ewcl100/shared/adamw0.05-vs-adam0/probe/wins}{1/3}
\pndef{e13d/cifar10-5t/ewcl100/shared/adamw0.05-vs-adaml21e-4/acc/ci}{[$-$11.7, $+$6.0]}
\pndef{e13d/cifar10-5t/ewcl100/shared/adamw0.05-vs-adaml21e-4/acc/diff}{$-$2.9}
\pndef{e13d/cifar10-5t/ewcl100/shared/adamw0.05-vs-adaml21e-4/acc/hw}{8.9}
\pndef{e13d/cifar10-5t/ewcl100/shared/adamw0.05-vs-adaml21e-4/acc/n}{3}
\pndef{e13d/cifar10-5t/ewcl100/shared/adamw0.05-vs-adaml21e-4/acc/p}{0.297}
\pndef{e13d/cifar10-5t/ewcl100/shared/adamw0.05-vs-adaml21e-4/acc/wins}{1/3}
\pndef{e13d/cifar10-5t/ewcl100/shared/adamw0.05-vs-adaml21e-4/probe/ci}{[$-$1.4, $-$0.5]}
\pndef{e13d/cifar10-5t/ewcl100/shared/adamw0.05-vs-adaml21e-4/probe/diff}{$-$1.0}
\pndef{e13d/cifar10-5t/ewcl100/shared/adamw0.05-vs-adaml21e-4/probe/hw}{0.5}
\pndef{e13d/cifar10-5t/ewcl100/shared/adamw0.05-vs-adaml21e-4/probe/n}{3}
\pndef{e13d/cifar10-5t/ewcl100/shared/adamw0.05-vs-adaml21e-4/probe/p}{0.013}
\pndef{e13d/cifar10-5t/ewcl100/shared/adamw0.05-vs-adaml21e-4/probe/wins}{0/3}
\pndef{e13d/cifar10-5t/ewcl100/shared/adamw0.05-vs-adaml25e-4/acc/ci}{[$-$12.1, $+$7.6]}
\pndef{e13d/cifar10-5t/ewcl100/shared/adamw0.05-vs-adaml25e-4/acc/diff}{$-$2.2}
\pndef{e13d/cifar10-5t/ewcl100/shared/adamw0.05-vs-adaml25e-4/acc/hw}{9.9}
\pndef{e13d/cifar10-5t/ewcl100/shared/adamw0.05-vs-adaml25e-4/acc/n}{3}
\pndef{e13d/cifar10-5t/ewcl100/shared/adamw0.05-vs-adaml25e-4/acc/p}{0.431}
\pndef{e13d/cifar10-5t/ewcl100/shared/adamw0.05-vs-adaml25e-4/acc/wins}{1/3}
\pndef{e13d/cifar10-5t/ewcl100/shared/adamw0.05-vs-adaml25e-4/probe/ci}{[$-$1.3, $-$0.3]}
\pndef{e13d/cifar10-5t/ewcl100/shared/adamw0.05-vs-adaml25e-4/probe/diff}{$-$0.8}
\pndef{e13d/cifar10-5t/ewcl100/shared/adamw0.05-vs-adaml25e-4/probe/hw}{0.5}
\pndef{e13d/cifar10-5t/ewcl100/shared/adamw0.05-vs-adaml25e-4/probe/n}{3}
\pndef{e13d/cifar10-5t/ewcl100/shared/adamw0.05-vs-adaml25e-4/probe/p}{0.024}
\pndef{e13d/cifar10-5t/ewcl100/shared/adamw0.05-vs-adaml25e-4/probe/wins}{0/3}
\pndef{e13d/cifar10-5t/ewcl100/shared/adamw0.05-vs-sgd1e-4/acc/ci}{[$-$24.8, $-$6.8]}
\pndef{e13d/cifar10-5t/ewcl100/shared/adamw0.05-vs-sgd1e-4/acc/diff}{$-$15.8}
\pndef{e13d/cifar10-5t/ewcl100/shared/adamw0.05-vs-sgd1e-4/acc/hw}{9.0}
\pndef{e13d/cifar10-5t/ewcl100/shared/adamw0.05-vs-sgd1e-4/acc/n}{3}
\pndef{e13d/cifar10-5t/ewcl100/shared/adamw0.05-vs-sgd1e-4/acc/p}{0.017}
\pndef{e13d/cifar10-5t/ewcl100/shared/adamw0.05-vs-sgd1e-4/acc/wins}{0/3}
\pndef{e13d/cifar10-5t/ewcl100/shared/adamw0.05-vs-sgd1e-4/probe/ci}{[$+$2.6, $+$3.0]}
\pndef{e13d/cifar10-5t/ewcl100/shared/adamw0.05-vs-sgd1e-4/probe/diff}{$+$2.8}
\pndef{e13d/cifar10-5t/ewcl100/shared/adamw0.05-vs-sgd1e-4/probe/hw}{0.2}
\pndef{e13d/cifar10-5t/ewcl100/shared/adamw0.05-vs-sgd1e-4/probe/n}{3}
\pndef{e13d/cifar10-5t/ewcl100/shared/adamw0.05-vs-sgd1e-4/probe/p}{$<$0.001}
\pndef{e13d/cifar10-5t/ewcl100/shared/adamw0.05-vs-sgd1e-4/probe/wins}{3/3}
\pndef{e13d/cifar10-5t/lwf/shared/adaml21e-4-vs-adam0/acc/ci}{[$-$0.6, $+$0.4]}
\pndef{e13d/cifar10-5t/lwf/shared/adaml21e-4-vs-adam0/acc/diff}{$-$0.1}
\pndef{e13d/cifar10-5t/lwf/shared/adaml21e-4-vs-adam0/acc/hw}{0.5}
\pndef{e13d/cifar10-5t/lwf/shared/adaml21e-4-vs-adam0/acc/n}{3}
\pndef{e13d/cifar10-5t/lwf/shared/adaml21e-4-vs-adam0/acc/p}{0.425}
\pndef{e13d/cifar10-5t/lwf/shared/adaml21e-4-vs-adam0/acc/wins}{1/3}
\pndef{e13d/cifar10-5t/lwf/shared/adaml21e-4-vs-adam0/probe/ci}{[$+$0.1, $+$1.0]}
\pndef{e13d/cifar10-5t/lwf/shared/adaml21e-4-vs-adam0/probe/diff}{$+$0.5}
\pndef{e13d/cifar10-5t/lwf/shared/adaml21e-4-vs-adam0/probe/hw}{0.5}
\pndef{e13d/cifar10-5t/lwf/shared/adaml21e-4-vs-adam0/probe/n}{3}
\pndef{e13d/cifar10-5t/lwf/shared/adaml21e-4-vs-adam0/probe/p}{0.041}
\pndef{e13d/cifar10-5t/lwf/shared/adaml21e-4-vs-adam0/probe/wins}{3/3}
\pndef{e13d/cifar10-5t/lwf/shared/adaml21e-4-vs-adaml25e-4/acc/ci}{[$+$0.3, $+$1.1]}
\pndef{e13d/cifar10-5t/lwf/shared/adaml21e-4-vs-adaml25e-4/acc/diff}{$+$0.7}
\pndef{e13d/cifar10-5t/lwf/shared/adaml21e-4-vs-adaml25e-4/acc/hw}{0.4}
\pndef{e13d/cifar10-5t/lwf/shared/adaml21e-4-vs-adaml25e-4/acc/n}{3}
\pndef{e13d/cifar10-5t/lwf/shared/adaml21e-4-vs-adaml25e-4/acc/p}{0.015}
\pndef{e13d/cifar10-5t/lwf/shared/adaml21e-4-vs-adaml25e-4/acc/wins}{3/3}
\pndef{e13d/cifar10-5t/lwf/shared/adaml21e-4-vs-adaml25e-4/probe/ci}{[$-$0.1, $+$0.6]}
\pndef{e13d/cifar10-5t/lwf/shared/adaml21e-4-vs-adaml25e-4/probe/diff}{$+$0.3}
\pndef{e13d/cifar10-5t/lwf/shared/adaml21e-4-vs-adaml25e-4/probe/hw}{0.3}
\pndef{e13d/cifar10-5t/lwf/shared/adaml21e-4-vs-adaml25e-4/probe/n}{3}
\pndef{e13d/cifar10-5t/lwf/shared/adaml21e-4-vs-adaml25e-4/probe/p}{0.084}
\pndef{e13d/cifar10-5t/lwf/shared/adaml21e-4-vs-adaml25e-4/probe/wins}{3/3}
\pndef{e13d/cifar10-5t/lwf/shared/adaml21e-4-vs-adamw0.05/acc/ci}{[$-$0.5, $+$0.2]}
\pndef{e13d/cifar10-5t/lwf/shared/adaml21e-4-vs-adamw0.05/acc/diff}{$-$0.2}
\pndef{e13d/cifar10-5t/lwf/shared/adaml21e-4-vs-adamw0.05/acc/hw}{0.3}
\pndef{e13d/cifar10-5t/lwf/shared/adaml21e-4-vs-adamw0.05/acc/n}{3}
\pndef{e13d/cifar10-5t/lwf/shared/adaml21e-4-vs-adamw0.05/acc/p}{0.166}
\pndef{e13d/cifar10-5t/lwf/shared/adaml21e-4-vs-adamw0.05/acc/wins}{0/3}
\pndef{e13d/cifar10-5t/lwf/shared/adaml21e-4-vs-adamw0.05/probe/ci}{[$+$0.2, $+$0.7]}
\pndef{e13d/cifar10-5t/lwf/shared/adaml21e-4-vs-adamw0.05/probe/diff}{$+$0.5}
\pndef{e13d/cifar10-5t/lwf/shared/adaml21e-4-vs-adamw0.05/probe/hw}{0.3}
\pndef{e13d/cifar10-5t/lwf/shared/adaml21e-4-vs-adamw0.05/probe/n}{3}
\pndef{e13d/cifar10-5t/lwf/shared/adaml21e-4-vs-adamw0.05/probe/p}{0.016}
\pndef{e13d/cifar10-5t/lwf/shared/adaml21e-4-vs-adamw0.05/probe/wins}{3/3}
\pndef{e13d/cifar10-5t/lwf/shared/adaml21e-4-vs-sgd1e-4/acc/ci}{[$+$0.2, $+$1.1]}
\pndef{e13d/cifar10-5t/lwf/shared/adaml21e-4-vs-sgd1e-4/acc/diff}{$+$0.6}
\pndef{e13d/cifar10-5t/lwf/shared/adaml21e-4-vs-sgd1e-4/acc/hw}{0.5}
\pndef{e13d/cifar10-5t/lwf/shared/adaml21e-4-vs-sgd1e-4/acc/n}{3}
\pndef{e13d/cifar10-5t/lwf/shared/adaml21e-4-vs-sgd1e-4/acc/p}{0.028}
\pndef{e13d/cifar10-5t/lwf/shared/adaml21e-4-vs-sgd1e-4/acc/wins}{3/3}
\pndef{e13d/cifar10-5t/lwf/shared/adaml21e-4-vs-sgd1e-4/probe/ci}{[$+$1.0, $+$2.8]}
\pndef{e13d/cifar10-5t/lwf/shared/adaml21e-4-vs-sgd1e-4/probe/diff}{$+$1.9}
\pndef{e13d/cifar10-5t/lwf/shared/adaml21e-4-vs-sgd1e-4/probe/hw}{0.9}
\pndef{e13d/cifar10-5t/lwf/shared/adaml21e-4-vs-sgd1e-4/probe/n}{3}
\pndef{e13d/cifar10-5t/lwf/shared/adaml21e-4-vs-sgd1e-4/probe/p}{0.012}
\pndef{e13d/cifar10-5t/lwf/shared/adaml21e-4-vs-sgd1e-4/probe/wins}{3/3}
\pndef{e13d/cifar10-5t/lwf/shared/adaml25e-4-vs-adam0/acc/ci}{[$-$1.5, $-$0.1]}
\pndef{e13d/cifar10-5t/lwf/shared/adaml25e-4-vs-adam0/acc/diff}{$-$0.8}
\pndef{e13d/cifar10-5t/lwf/shared/adaml25e-4-vs-adam0/acc/hw}{0.7}
\pndef{e13d/cifar10-5t/lwf/shared/adaml25e-4-vs-adam0/acc/n}{3}
\pndef{e13d/cifar10-5t/lwf/shared/adaml25e-4-vs-adam0/acc/p}{0.038}
\pndef{e13d/cifar10-5t/lwf/shared/adaml25e-4-vs-adam0/acc/wins}{0/3}
\pndef{e13d/cifar10-5t/lwf/shared/adaml25e-4-vs-adam0/probe/ci}{[$-$0.5, $+$1.1]}
\pndef{e13d/cifar10-5t/lwf/shared/adaml25e-4-vs-adam0/probe/diff}{$+$0.3}
\pndef{e13d/cifar10-5t/lwf/shared/adaml25e-4-vs-adam0/probe/hw}{0.8}
\pndef{e13d/cifar10-5t/lwf/shared/adaml25e-4-vs-adam0/probe/n}{3}
\pndef{e13d/cifar10-5t/lwf/shared/adaml25e-4-vs-adam0/probe/p}{0.258}
\pndef{e13d/cifar10-5t/lwf/shared/adaml25e-4-vs-adam0/probe/wins}{2/3}
\pndef{e13d/cifar10-5t/lwf/shared/adaml25e-4-vs-adaml21e-4/acc/ci}{[$-$1.1, $-$0.3]}
\pndef{e13d/cifar10-5t/lwf/shared/adaml25e-4-vs-adaml21e-4/acc/diff}{$-$0.7}
\pndef{e13d/cifar10-5t/lwf/shared/adaml25e-4-vs-adaml21e-4/acc/hw}{0.4}
\pndef{e13d/cifar10-5t/lwf/shared/adaml25e-4-vs-adaml21e-4/acc/n}{3}
\pndef{e13d/cifar10-5t/lwf/shared/adaml25e-4-vs-adaml21e-4/acc/p}{0.015}
\pndef{e13d/cifar10-5t/lwf/shared/adaml25e-4-vs-adaml21e-4/acc/wins}{0/3}
\pndef{e13d/cifar10-5t/lwf/shared/adaml25e-4-vs-adaml21e-4/probe/ci}{[$-$0.6, $+$0.1]}
\pndef{e13d/cifar10-5t/lwf/shared/adaml25e-4-vs-adaml21e-4/probe/diff}{$-$0.3}
\pndef{e13d/cifar10-5t/lwf/shared/adaml25e-4-vs-adaml21e-4/probe/hw}{0.3}
\pndef{e13d/cifar10-5t/lwf/shared/adaml25e-4-vs-adaml21e-4/probe/n}{3}
\pndef{e13d/cifar10-5t/lwf/shared/adaml25e-4-vs-adaml21e-4/probe/p}{0.084}
\pndef{e13d/cifar10-5t/lwf/shared/adaml25e-4-vs-adaml21e-4/probe/wins}{0/3}
\pndef{e13d/cifar10-5t/lwf/shared/adaml25e-4-vs-adamw0.05/acc/ci}{[$-$1.5, $-$0.2]}
\pndef{e13d/cifar10-5t/lwf/shared/adaml25e-4-vs-adamw0.05/acc/diff}{$-$0.9}
\pndef{e13d/cifar10-5t/lwf/shared/adaml25e-4-vs-adamw0.05/acc/hw}{0.7}
\pndef{e13d/cifar10-5t/lwf/shared/adaml25e-4-vs-adamw0.05/acc/n}{3}
\pndef{e13d/cifar10-5t/lwf/shared/adaml25e-4-vs-adamw0.05/acc/p}{0.029}
\pndef{e13d/cifar10-5t/lwf/shared/adaml25e-4-vs-adamw0.05/acc/wins}{0/3}
\pndef{e13d/cifar10-5t/lwf/shared/adaml25e-4-vs-adamw0.05/probe/ci}{[$-$0.1, $+$0.4]}
\pndef{e13d/cifar10-5t/lwf/shared/adaml25e-4-vs-adamw0.05/probe/diff}{$+$0.2}
\pndef{e13d/cifar10-5t/lwf/shared/adaml25e-4-vs-adamw0.05/probe/hw}{0.3}
\pndef{e13d/cifar10-5t/lwf/shared/adaml25e-4-vs-adamw0.05/probe/n}{3}
\pndef{e13d/cifar10-5t/lwf/shared/adaml25e-4-vs-adamw0.05/probe/p}{0.078}
\pndef{e13d/cifar10-5t/lwf/shared/adaml25e-4-vs-adamw0.05/probe/wins}{3/3}
\pndef{e13d/cifar10-5t/lwf/shared/adaml25e-4-vs-sgd1e-4/acc/ci}{[$-$0.9, $+$0.7]}
\pndef{e13d/cifar10-5t/lwf/shared/adaml25e-4-vs-sgd1e-4/acc/diff}{$-$0.1}
\pndef{e13d/cifar10-5t/lwf/shared/adaml25e-4-vs-sgd1e-4/acc/hw}{0.8}
\pndef{e13d/cifar10-5t/lwf/shared/adaml25e-4-vs-sgd1e-4/acc/n}{3}
\pndef{e13d/cifar10-5t/lwf/shared/adaml25e-4-vs-sgd1e-4/acc/p}{0.663}
\pndef{e13d/cifar10-5t/lwf/shared/adaml25e-4-vs-sgd1e-4/acc/wins}{1/3}
\pndef{e13d/cifar10-5t/lwf/shared/adaml25e-4-vs-sgd1e-4/probe/ci}{[$+$1.0, $+$2.2]}
\pndef{e13d/cifar10-5t/lwf/shared/adaml25e-4-vs-sgd1e-4/probe/diff}{$+$1.6}
\pndef{e13d/cifar10-5t/lwf/shared/adaml25e-4-vs-sgd1e-4/probe/hw}{0.6}
\pndef{e13d/cifar10-5t/lwf/shared/adaml25e-4-vs-sgd1e-4/probe/n}{3}
\pndef{e13d/cifar10-5t/lwf/shared/adaml25e-4-vs-sgd1e-4/probe/p}{0.007}
\pndef{e13d/cifar10-5t/lwf/shared/adaml25e-4-vs-sgd1e-4/probe/wins}{3/3}
\pndef{e13d/cifar10-5t/lwf/shared/adamw0.05-vs-adam0/acc/ci}{[$-$0.2, $+$0.3]}
\pndef{e13d/cifar10-5t/lwf/shared/adamw0.05-vs-adam0/acc/diff}{$+$0.1}
\pndef{e13d/cifar10-5t/lwf/shared/adamw0.05-vs-adam0/acc/hw}{0.2}
\pndef{e13d/cifar10-5t/lwf/shared/adamw0.05-vs-adam0/acc/n}{3}
\pndef{e13d/cifar10-5t/lwf/shared/adamw0.05-vs-adam0/acc/p}{0.368}
\pndef{e13d/cifar10-5t/lwf/shared/adamw0.05-vs-adam0/acc/wins}{2/3}
\pndef{e13d/cifar10-5t/lwf/shared/adamw0.05-vs-adam0/probe/ci}{[$-$0.5, $+$0.7]}
\pndef{e13d/cifar10-5t/lwf/shared/adamw0.05-vs-adam0/probe/diff}{$+$0.1}
\pndef{e13d/cifar10-5t/lwf/shared/adamw0.05-vs-adam0/probe/hw}{0.6}
\pndef{e13d/cifar10-5t/lwf/shared/adamw0.05-vs-adam0/probe/n}{3}
\pndef{e13d/cifar10-5t/lwf/shared/adamw0.05-vs-adam0/probe/p}{0.558}
\pndef{e13d/cifar10-5t/lwf/shared/adamw0.05-vs-adam0/probe/wins}{2/3}
\pndef{e13d/cifar10-5t/lwf/shared/adamw0.05-vs-adaml21e-4/acc/ci}{[$-$0.2, $+$0.5]}
\pndef{e13d/cifar10-5t/lwf/shared/adamw0.05-vs-adaml21e-4/acc/diff}{$+$0.2}
\pndef{e13d/cifar10-5t/lwf/shared/adamw0.05-vs-adaml21e-4/acc/hw}{0.3}
\pndef{e13d/cifar10-5t/lwf/shared/adamw0.05-vs-adaml21e-4/acc/n}{3}
\pndef{e13d/cifar10-5t/lwf/shared/adamw0.05-vs-adaml21e-4/acc/p}{0.166}
\pndef{e13d/cifar10-5t/lwf/shared/adamw0.05-vs-adaml21e-4/acc/wins}{3/3}
\pndef{e13d/cifar10-5t/lwf/shared/adamw0.05-vs-adaml21e-4/probe/ci}{[$-$0.7, $-$0.2]}
\pndef{e13d/cifar10-5t/lwf/shared/adamw0.05-vs-adaml21e-4/probe/diff}{$-$0.5}
\pndef{e13d/cifar10-5t/lwf/shared/adamw0.05-vs-adaml21e-4/probe/hw}{0.3}
\pndef{e13d/cifar10-5t/lwf/shared/adamw0.05-vs-adaml21e-4/probe/n}{3}
\pndef{e13d/cifar10-5t/lwf/shared/adamw0.05-vs-adaml21e-4/probe/p}{0.016}
\pndef{e13d/cifar10-5t/lwf/shared/adamw0.05-vs-adaml21e-4/probe/wins}{0/3}
\pndef{e13d/cifar10-5t/lwf/shared/adamw0.05-vs-adaml25e-4/acc/ci}{[$+$0.2, $+$1.5]}
\pndef{e13d/cifar10-5t/lwf/shared/adamw0.05-vs-adaml25e-4/acc/diff}{$+$0.9}
\pndef{e13d/cifar10-5t/lwf/shared/adamw0.05-vs-adaml25e-4/acc/hw}{0.7}
\pndef{e13d/cifar10-5t/lwf/shared/adamw0.05-vs-adaml25e-4/acc/n}{3}
\pndef{e13d/cifar10-5t/lwf/shared/adamw0.05-vs-adaml25e-4/acc/p}{0.029}
\pndef{e13d/cifar10-5t/lwf/shared/adamw0.05-vs-adaml25e-4/acc/wins}{3/3}
\pndef{e13d/cifar10-5t/lwf/shared/adamw0.05-vs-adaml25e-4/probe/ci}{[$-$0.4, $+$0.1]}
\pndef{e13d/cifar10-5t/lwf/shared/adamw0.05-vs-adaml25e-4/probe/diff}{$-$0.2}
\pndef{e13d/cifar10-5t/lwf/shared/adamw0.05-vs-adaml25e-4/probe/hw}{0.3}
\pndef{e13d/cifar10-5t/lwf/shared/adamw0.05-vs-adaml25e-4/probe/n}{3}
\pndef{e13d/cifar10-5t/lwf/shared/adamw0.05-vs-adaml25e-4/probe/p}{0.078}
\pndef{e13d/cifar10-5t/lwf/shared/adamw0.05-vs-adaml25e-4/probe/wins}{0/3}
\pndef{e13d/cifar10-5t/lwf/shared/adamw0.05-vs-sgd1e-4/acc/ci}{[$+$0.2, $+$1.3]}
\pndef{e13d/cifar10-5t/lwf/shared/adamw0.05-vs-sgd1e-4/acc/diff}{$+$0.8}
\pndef{e13d/cifar10-5t/lwf/shared/adamw0.05-vs-sgd1e-4/acc/hw}{0.6}
\pndef{e13d/cifar10-5t/lwf/shared/adamw0.05-vs-sgd1e-4/acc/n}{3}
\pndef{e13d/cifar10-5t/lwf/shared/adamw0.05-vs-sgd1e-4/acc/p}{0.026}
\pndef{e13d/cifar10-5t/lwf/shared/adamw0.05-vs-sgd1e-4/acc/wins}{3/3}
\pndef{e13d/cifar10-5t/lwf/shared/adamw0.05-vs-sgd1e-4/probe/ci}{[$+$0.6, $+$2.3]}
\pndef{e13d/cifar10-5t/lwf/shared/adamw0.05-vs-sgd1e-4/probe/diff}{$+$1.4}
\pndef{e13d/cifar10-5t/lwf/shared/adamw0.05-vs-sgd1e-4/probe/hw}{0.8}
\pndef{e13d/cifar10-5t/lwf/shared/adamw0.05-vs-sgd1e-4/probe/n}{3}
\pndef{e13d/cifar10-5t/lwf/shared/adamw0.05-vs-sgd1e-4/probe/p}{0.018}
\pndef{e13d/cifar10-5t/lwf/shared/adamw0.05-vs-sgd1e-4/probe/wins}{3/3}
\pndef{e13d/cifar10-5t/uniform/shared/adaml21e-4-vs-adam0/acc/ci}{[$-$22.3, $+$17.7]}
\pndef{e13d/cifar10-5t/uniform/shared/adaml21e-4-vs-adam0/acc/diff}{$-$2.3}
\pndef{e13d/cifar10-5t/uniform/shared/adaml21e-4-vs-adam0/acc/hw}{20.0}
\pndef{e13d/cifar10-5t/uniform/shared/adaml21e-4-vs-adam0/acc/n}{3}
\pndef{e13d/cifar10-5t/uniform/shared/adaml21e-4-vs-adam0/acc/p}{0.669}
\pndef{e13d/cifar10-5t/uniform/shared/adaml21e-4-vs-adam0/acc/wins}{1/3}
\pndef{e13d/cifar10-5t/uniform/shared/adaml21e-4-vs-adam0/probe/ci}{[$-$6.3, $-$1.5]}
\pndef{e13d/cifar10-5t/uniform/shared/adaml21e-4-vs-adam0/probe/diff}{$-$3.9}
\pndef{e13d/cifar10-5t/uniform/shared/adaml21e-4-vs-adam0/probe/hw}{2.4}
\pndef{e13d/cifar10-5t/uniform/shared/adaml21e-4-vs-adam0/probe/n}{3}
\pndef{e13d/cifar10-5t/uniform/shared/adaml21e-4-vs-adam0/probe/p}{0.020}
\pndef{e13d/cifar10-5t/uniform/shared/adaml21e-4-vs-adam0/probe/wins}{0/3}
\pndef{e13d/cifar10-5t/uniform/shared/adaml21e-4-vs-adaml25e-4/acc/ci}{[$-$3.1, $+$9.4]}
\pndef{e13d/cifar10-5t/uniform/shared/adaml21e-4-vs-adaml25e-4/acc/diff}{$+$3.1}
\pndef{e13d/cifar10-5t/uniform/shared/adaml21e-4-vs-adaml25e-4/acc/hw}{6.2}
\pndef{e13d/cifar10-5t/uniform/shared/adaml21e-4-vs-adaml25e-4/acc/n}{3}
\pndef{e13d/cifar10-5t/uniform/shared/adaml21e-4-vs-adaml25e-4/acc/p}{0.163}
\pndef{e13d/cifar10-5t/uniform/shared/adaml21e-4-vs-adaml25e-4/acc/wins}{3/3}
\pndef{e13d/cifar10-5t/uniform/shared/adaml21e-4-vs-adaml25e-4/probe/ci}{[$+$1.8, $+$6.5]}
\pndef{e13d/cifar10-5t/uniform/shared/adaml21e-4-vs-adaml25e-4/probe/diff}{$+$4.1}
\pndef{e13d/cifar10-5t/uniform/shared/adaml21e-4-vs-adaml25e-4/probe/hw}{2.4}
\pndef{e13d/cifar10-5t/uniform/shared/adaml21e-4-vs-adaml25e-4/probe/n}{3}
\pndef{e13d/cifar10-5t/uniform/shared/adaml21e-4-vs-adaml25e-4/probe/p}{0.017}
\pndef{e13d/cifar10-5t/uniform/shared/adaml21e-4-vs-adaml25e-4/probe/wins}{3/3}
\pndef{e13d/cifar10-5t/uniform/shared/adaml21e-4-vs-adamw0.05/acc/ci}{[$-$18.6, $+$11.5]}
\pndef{e13d/cifar10-5t/uniform/shared/adaml21e-4-vs-adamw0.05/acc/diff}{$-$3.6}
\pndef{e13d/cifar10-5t/uniform/shared/adaml21e-4-vs-adamw0.05/acc/hw}{15.1}
\pndef{e13d/cifar10-5t/uniform/shared/adaml21e-4-vs-adamw0.05/acc/n}{3}
\pndef{e13d/cifar10-5t/uniform/shared/adaml21e-4-vs-adamw0.05/acc/p}{0.417}
\pndef{e13d/cifar10-5t/uniform/shared/adaml21e-4-vs-adamw0.05/acc/wins}{1/3}
\pndef{e13d/cifar10-5t/uniform/shared/adaml21e-4-vs-adamw0.05/probe/ci}{[$-$3.7, $-$2.9]}
\pndef{e13d/cifar10-5t/uniform/shared/adaml21e-4-vs-adamw0.05/probe/diff}{$-$3.3}
\pndef{e13d/cifar10-5t/uniform/shared/adaml21e-4-vs-adamw0.05/probe/hw}{0.4}
\pndef{e13d/cifar10-5t/uniform/shared/adaml21e-4-vs-adamw0.05/probe/n}{3}
\pndef{e13d/cifar10-5t/uniform/shared/adaml21e-4-vs-adamw0.05/probe/p}{$<$0.001}
\pndef{e13d/cifar10-5t/uniform/shared/adaml21e-4-vs-adamw0.05/probe/wins}{0/3}
\pndef{e13d/cifar10-5t/uniform/shared/adaml21e-4-vs-sgd1e-4/acc/ci}{[$-$24.8, $+$3.5]}
\pndef{e13d/cifar10-5t/uniform/shared/adaml21e-4-vs-sgd1e-4/acc/diff}{$-$10.7}
\pndef{e13d/cifar10-5t/uniform/shared/adaml21e-4-vs-sgd1e-4/acc/hw}{14.1}
\pndef{e13d/cifar10-5t/uniform/shared/adaml21e-4-vs-sgd1e-4/acc/n}{3}
\pndef{e13d/cifar10-5t/uniform/shared/adaml21e-4-vs-sgd1e-4/acc/p}{0.083}
\pndef{e13d/cifar10-5t/uniform/shared/adaml21e-4-vs-sgd1e-4/acc/wins}{0/3}
\pndef{e13d/cifar10-5t/uniform/shared/adaml21e-4-vs-sgd1e-4/probe/ci}{[$-$4.1, $-$1.4]}
\pndef{e13d/cifar10-5t/uniform/shared/adaml21e-4-vs-sgd1e-4/probe/diff}{$-$2.7}
\pndef{e13d/cifar10-5t/uniform/shared/adaml21e-4-vs-sgd1e-4/probe/hw}{1.3}
\pndef{e13d/cifar10-5t/uniform/shared/adaml21e-4-vs-sgd1e-4/probe/n}{3}
\pndef{e13d/cifar10-5t/uniform/shared/adaml21e-4-vs-sgd1e-4/probe/p}{0.013}
\pndef{e13d/cifar10-5t/uniform/shared/adaml21e-4-vs-sgd1e-4/probe/wins}{0/3}
\pndef{e13d/cifar10-5t/uniform/shared/adaml25e-4-vs-adam0/acc/ci}{[$-$30.2, $+$19.3]}
\pndef{e13d/cifar10-5t/uniform/shared/adaml25e-4-vs-adam0/acc/diff}{$-$5.4}
\pndef{e13d/cifar10-5t/uniform/shared/adaml25e-4-vs-adam0/acc/hw}{24.7}
\pndef{e13d/cifar10-5t/uniform/shared/adaml25e-4-vs-adam0/acc/n}{3}
\pndef{e13d/cifar10-5t/uniform/shared/adaml25e-4-vs-adam0/acc/p}{0.444}
\pndef{e13d/cifar10-5t/uniform/shared/adaml25e-4-vs-adam0/acc/wins}{1/3}
\pndef{e13d/cifar10-5t/uniform/shared/adaml25e-4-vs-adam0/probe/ci}{[$-$8.9, $-$7.1]}
\pndef{e13d/cifar10-5t/uniform/shared/adaml25e-4-vs-adam0/probe/diff}{$-$8.0}
\pndef{e13d/cifar10-5t/uniform/shared/adaml25e-4-vs-adam0/probe/hw}{0.9}
\pndef{e13d/cifar10-5t/uniform/shared/adaml25e-4-vs-adam0/probe/n}{3}
\pndef{e13d/cifar10-5t/uniform/shared/adaml25e-4-vs-adam0/probe/p}{$<$0.001}
\pndef{e13d/cifar10-5t/uniform/shared/adaml25e-4-vs-adam0/probe/wins}{0/3}
\pndef{e13d/cifar10-5t/uniform/shared/adaml25e-4-vs-adaml21e-4/acc/ci}{[$-$9.4, $+$3.1]}
\pndef{e13d/cifar10-5t/uniform/shared/adaml25e-4-vs-adaml21e-4/acc/diff}{$-$3.1}
\pndef{e13d/cifar10-5t/uniform/shared/adaml25e-4-vs-adaml21e-4/acc/hw}{6.2}
\pndef{e13d/cifar10-5t/uniform/shared/adaml25e-4-vs-adaml21e-4/acc/n}{3}
\pndef{e13d/cifar10-5t/uniform/shared/adaml25e-4-vs-adaml21e-4/acc/p}{0.163}
\pndef{e13d/cifar10-5t/uniform/shared/adaml25e-4-vs-adaml21e-4/acc/wins}{0/3}
\pndef{e13d/cifar10-5t/uniform/shared/adaml25e-4-vs-adaml21e-4/probe/ci}{[$-$6.5, $-$1.8]}
\pndef{e13d/cifar10-5t/uniform/shared/adaml25e-4-vs-adaml21e-4/probe/diff}{$-$4.1}
\pndef{e13d/cifar10-5t/uniform/shared/adaml25e-4-vs-adaml21e-4/probe/hw}{2.4}
\pndef{e13d/cifar10-5t/uniform/shared/adaml25e-4-vs-adaml21e-4/probe/n}{3}
\pndef{e13d/cifar10-5t/uniform/shared/adaml25e-4-vs-adaml21e-4/probe/p}{0.017}
\pndef{e13d/cifar10-5t/uniform/shared/adaml25e-4-vs-adaml21e-4/probe/wins}{0/3}
\pndef{e13d/cifar10-5t/uniform/shared/adaml25e-4-vs-adamw0.05/acc/ci}{[$-$26.3, $+$12.9]}
\pndef{e13d/cifar10-5t/uniform/shared/adaml25e-4-vs-adamw0.05/acc/diff}{$-$6.7}
\pndef{e13d/cifar10-5t/uniform/shared/adaml25e-4-vs-adamw0.05/acc/hw}{19.6}
\pndef{e13d/cifar10-5t/uniform/shared/adaml25e-4-vs-adamw0.05/acc/n}{3}
\pndef{e13d/cifar10-5t/uniform/shared/adaml25e-4-vs-adamw0.05/acc/p}{0.279}
\pndef{e13d/cifar10-5t/uniform/shared/adaml25e-4-vs-adamw0.05/acc/wins}{1/3}
\pndef{e13d/cifar10-5t/uniform/shared/adaml25e-4-vs-adamw0.05/probe/ci}{[$-$9.8, $-$5.1]}
\pndef{e13d/cifar10-5t/uniform/shared/adaml25e-4-vs-adamw0.05/probe/diff}{$-$7.5}
\pndef{e13d/cifar10-5t/uniform/shared/adaml25e-4-vs-adamw0.05/probe/hw}{2.3}
\pndef{e13d/cifar10-5t/uniform/shared/adaml25e-4-vs-adamw0.05/probe/n}{3}
\pndef{e13d/cifar10-5t/uniform/shared/adaml25e-4-vs-adamw0.05/probe/p}{0.005}
\pndef{e13d/cifar10-5t/uniform/shared/adaml25e-4-vs-adamw0.05/probe/wins}{0/3}
\pndef{e13d/cifar10-5t/uniform/shared/adaml25e-4-vs-sgd1e-4/acc/ci}{[$-$23.8, $-$3.8]}
\pndef{e13d/cifar10-5t/uniform/shared/adaml25e-4-vs-sgd1e-4/acc/diff}{$-$13.8}
\pndef{e13d/cifar10-5t/uniform/shared/adaml25e-4-vs-sgd1e-4/acc/hw}{10.0}
\pndef{e13d/cifar10-5t/uniform/shared/adaml25e-4-vs-sgd1e-4/acc/n}{3}
\pndef{e13d/cifar10-5t/uniform/shared/adaml25e-4-vs-sgd1e-4/acc/p}{0.027}
\pndef{e13d/cifar10-5t/uniform/shared/adaml25e-4-vs-sgd1e-4/acc/wins}{0/3}
\pndef{e13d/cifar10-5t/uniform/shared/adaml25e-4-vs-sgd1e-4/probe/ci}{[$-$8.1, $-$5.7]}
\pndef{e13d/cifar10-5t/uniform/shared/adaml25e-4-vs-sgd1e-4/probe/diff}{$-$6.9}
\pndef{e13d/cifar10-5t/uniform/shared/adaml25e-4-vs-sgd1e-4/probe/hw}{1.2}
\pndef{e13d/cifar10-5t/uniform/shared/adaml25e-4-vs-sgd1e-4/probe/n}{3}
\pndef{e13d/cifar10-5t/uniform/shared/adaml25e-4-vs-sgd1e-4/probe/p}{0.002}
\pndef{e13d/cifar10-5t/uniform/shared/adaml25e-4-vs-sgd1e-4/probe/wins}{0/3}
\pndef{e13d/cifar10-5t/uniform/shared/adamw0.05-vs-adam0/acc/ci}{[$-$3.9, $+$6.4]}
\pndef{e13d/cifar10-5t/uniform/shared/adamw0.05-vs-adam0/acc/diff}{$+$1.3}
\pndef{e13d/cifar10-5t/uniform/shared/adamw0.05-vs-adam0/acc/hw}{5.2}
\pndef{e13d/cifar10-5t/uniform/shared/adamw0.05-vs-adam0/acc/n}{3}
\pndef{e13d/cifar10-5t/uniform/shared/adamw0.05-vs-adam0/acc/p}{0.408}
\pndef{e13d/cifar10-5t/uniform/shared/adamw0.05-vs-adam0/acc/wins}{2/3}
\pndef{e13d/cifar10-5t/uniform/shared/adamw0.05-vs-adam0/probe/ci}{[$-$2.8, $+$1.7]}
\pndef{e13d/cifar10-5t/uniform/shared/adamw0.05-vs-adam0/probe/diff}{$-$0.5}
\pndef{e13d/cifar10-5t/uniform/shared/adamw0.05-vs-adam0/probe/hw}{2.2}
\pndef{e13d/cifar10-5t/uniform/shared/adamw0.05-vs-adam0/probe/n}{3}
\pndef{e13d/cifar10-5t/uniform/shared/adamw0.05-vs-adam0/probe/p}{0.402}
\pndef{e13d/cifar10-5t/uniform/shared/adamw0.05-vs-adam0/probe/wins}{1/3}
\pndef{e13d/cifar10-5t/uniform/shared/adamw0.05-vs-adaml21e-4/acc/ci}{[$-$11.5, $+$18.6]}
\pndef{e13d/cifar10-5t/uniform/shared/adamw0.05-vs-adaml21e-4/acc/diff}{$+$3.6}
\pndef{e13d/cifar10-5t/uniform/shared/adamw0.05-vs-adaml21e-4/acc/hw}{15.1}
\pndef{e13d/cifar10-5t/uniform/shared/adamw0.05-vs-adaml21e-4/acc/n}{3}
\pndef{e13d/cifar10-5t/uniform/shared/adamw0.05-vs-adaml21e-4/acc/p}{0.417}
\pndef{e13d/cifar10-5t/uniform/shared/adamw0.05-vs-adaml21e-4/acc/wins}{2/3}
\pndef{e13d/cifar10-5t/uniform/shared/adamw0.05-vs-adaml21e-4/probe/ci}{[$+$2.9, $+$3.7]}
\pndef{e13d/cifar10-5t/uniform/shared/adamw0.05-vs-adaml21e-4/probe/diff}{$+$3.3}
\pndef{e13d/cifar10-5t/uniform/shared/adamw0.05-vs-adaml21e-4/probe/hw}{0.4}
\pndef{e13d/cifar10-5t/uniform/shared/adamw0.05-vs-adaml21e-4/probe/n}{3}
\pndef{e13d/cifar10-5t/uniform/shared/adamw0.05-vs-adaml21e-4/probe/p}{$<$0.001}
\pndef{e13d/cifar10-5t/uniform/shared/adamw0.05-vs-adaml21e-4/probe/wins}{3/3}
\pndef{e13d/cifar10-5t/uniform/shared/adamw0.05-vs-adaml25e-4/acc/ci}{[$-$12.9, $+$26.3]}
\pndef{e13d/cifar10-5t/uniform/shared/adamw0.05-vs-adaml25e-4/acc/diff}{$+$6.7}
\pndef{e13d/cifar10-5t/uniform/shared/adamw0.05-vs-adaml25e-4/acc/hw}{19.6}
\pndef{e13d/cifar10-5t/uniform/shared/adamw0.05-vs-adaml25e-4/acc/n}{3}
\pndef{e13d/cifar10-5t/uniform/shared/adamw0.05-vs-adaml25e-4/acc/p}{0.279}
\pndef{e13d/cifar10-5t/uniform/shared/adamw0.05-vs-adaml25e-4/acc/wins}{2/3}
\pndef{e13d/cifar10-5t/uniform/shared/adamw0.05-vs-adaml25e-4/probe/ci}{[$+$5.1, $+$9.8]}
\pndef{e13d/cifar10-5t/uniform/shared/adamw0.05-vs-adaml25e-4/probe/diff}{$+$7.5}
\pndef{e13d/cifar10-5t/uniform/shared/adamw0.05-vs-adaml25e-4/probe/hw}{2.3}
\pndef{e13d/cifar10-5t/uniform/shared/adamw0.05-vs-adaml25e-4/probe/n}{3}
\pndef{e13d/cifar10-5t/uniform/shared/adamw0.05-vs-adaml25e-4/probe/p}{0.005}
\pndef{e13d/cifar10-5t/uniform/shared/adamw0.05-vs-adaml25e-4/probe/wins}{3/3}
\pndef{e13d/cifar10-5t/uniform/shared/adamw0.05-vs-sgd1e-4/acc/ci}{[$-$36.1, $+$21.9]}
\pndef{e13d/cifar10-5t/uniform/shared/adamw0.05-vs-sgd1e-4/acc/diff}{$-$7.1}
\pndef{e13d/cifar10-5t/uniform/shared/adamw0.05-vs-sgd1e-4/acc/hw}{29.0}
\pndef{e13d/cifar10-5t/uniform/shared/adamw0.05-vs-sgd1e-4/acc/n}{3}
\pndef{e13d/cifar10-5t/uniform/shared/adamw0.05-vs-sgd1e-4/acc/p}{0.402}
\pndef{e13d/cifar10-5t/uniform/shared/adamw0.05-vs-sgd1e-4/acc/wins}{1/3}
\pndef{e13d/cifar10-5t/uniform/shared/adamw0.05-vs-sgd1e-4/probe/ci}{[$-$0.6, $+$1.8]}
\pndef{e13d/cifar10-5t/uniform/shared/adamw0.05-vs-sgd1e-4/probe/diff}{$+$0.6}
\pndef{e13d/cifar10-5t/uniform/shared/adamw0.05-vs-sgd1e-4/probe/hw}{1.2}
\pndef{e13d/cifar10-5t/uniform/shared/adamw0.05-vs-sgd1e-4/probe/n}{3}
\pndef{e13d/cifar10-5t/uniform/shared/adamw0.05-vs-sgd1e-4/probe/p}{0.175}
\pndef{e13d/cifar10-5t/uniform/shared/adamw0.05-vs-sgd1e-4/probe/wins}{3/3}
\pndef{e13d/cifar100-10t-cil/der/shared/adaml21e-4-vs-adam0/acc/ci}{[$-$1.9, $-$1.4]}
\pndef{e13d/cifar100-10t-cil/der/shared/adaml21e-4-vs-adam0/acc/diff}{$-$1.6}
\pndef{e13d/cifar100-10t-cil/der/shared/adaml21e-4-vs-adam0/acc/hw}{0.2}
\pndef{e13d/cifar100-10t-cil/der/shared/adaml21e-4-vs-adam0/acc/n}{3}
\pndef{e13d/cifar100-10t-cil/der/shared/adaml21e-4-vs-adam0/acc/p}{0.001}
\pndef{e13d/cifar100-10t-cil/der/shared/adaml21e-4-vs-adam0/acc/wins}{0/3}
\pndef{e13d/cifar100-10t-cil/der/shared/adaml21e-4-vs-adam0/cilunit/ci}{[$-$6.4, $-$1.9]}
\pndef{e13d/cifar100-10t-cil/der/shared/adaml21e-4-vs-adam0/cilunit/diff}{$-$4.1}
\pndef{e13d/cifar100-10t-cil/der/shared/adaml21e-4-vs-adam0/cilunit/hw}{2.2}
\pndef{e13d/cifar100-10t-cil/der/shared/adaml21e-4-vs-adam0/cilunit/n}{3}
\pndef{e13d/cifar100-10t-cil/der/shared/adaml21e-4-vs-adam0/cilunit/p}{0.015}
\pndef{e13d/cifar100-10t-cil/der/shared/adaml21e-4-vs-adam0/cilunit/wins}{0/3}
\pndef{e13d/cifar100-10t-cil/der/shared/adaml21e-4-vs-adam0/cilwa/ci}{[$-$3.9, $+$1.0]}
\pndef{e13d/cifar100-10t-cil/der/shared/adaml21e-4-vs-adam0/cilwa/diff}{$-$1.4}
\pndef{e13d/cifar100-10t-cil/der/shared/adaml21e-4-vs-adam0/cilwa/hw}{2.5}
\pndef{e13d/cifar100-10t-cil/der/shared/adaml21e-4-vs-adam0/cilwa/n}{3}
\pndef{e13d/cifar100-10t-cil/der/shared/adaml21e-4-vs-adam0/cilwa/p}{0.129}
\pndef{e13d/cifar100-10t-cil/der/shared/adaml21e-4-vs-adam0/cilwa/wins}{0/3}
\pndef{e13d/cifar100-10t-cil/der/shared/adaml21e-4-vs-adam0/probe/ci}{[$-$8.7, $+$2.8]}
\pndef{e13d/cifar100-10t-cil/der/shared/adaml21e-4-vs-adam0/probe/diff}{$-$3.0}
\pndef{e13d/cifar100-10t-cil/der/shared/adaml21e-4-vs-adam0/probe/hw}{5.8}
\pndef{e13d/cifar100-10t-cil/der/shared/adaml21e-4-vs-adam0/probe/n}{3}
\pndef{e13d/cifar100-10t-cil/der/shared/adaml21e-4-vs-adam0/probe/p}{0.158}
\pndef{e13d/cifar100-10t-cil/der/shared/adaml21e-4-vs-adam0/probe/wins}{0/3}
\pndef{e13d/cifar100-10t-cil/der/shared/adaml21e-4-vs-adaml25e-4/acc/ci}{[$-$0.5, $+$1.9]}
\pndef{e13d/cifar100-10t-cil/der/shared/adaml21e-4-vs-adaml25e-4/acc/diff}{$+$0.7}
\pndef{e13d/cifar100-10t-cil/der/shared/adaml21e-4-vs-adaml25e-4/acc/hw}{1.2}
\pndef{e13d/cifar100-10t-cil/der/shared/adaml21e-4-vs-adaml25e-4/acc/n}{3}
\pndef{e13d/cifar100-10t-cil/der/shared/adaml21e-4-vs-adaml25e-4/acc/p}{0.140}
\pndef{e13d/cifar100-10t-cil/der/shared/adaml21e-4-vs-adaml25e-4/acc/wins}{3/3}
\pndef{e13d/cifar100-10t-cil/der/shared/adaml21e-4-vs-adaml25e-4/cilunit/ci}{[$+$1.0, $+$3.5]}
\pndef{e13d/cifar100-10t-cil/der/shared/adaml21e-4-vs-adaml25e-4/cilunit/diff}{$+$2.2}
\pndef{e13d/cifar100-10t-cil/der/shared/adaml21e-4-vs-adaml25e-4/cilunit/hw}{1.2}
\pndef{e13d/cifar100-10t-cil/der/shared/adaml21e-4-vs-adaml25e-4/cilunit/n}{3}
\pndef{e13d/cifar100-10t-cil/der/shared/adaml21e-4-vs-adaml25e-4/cilunit/p}{0.017}
\pndef{e13d/cifar100-10t-cil/der/shared/adaml21e-4-vs-adaml25e-4/cilunit/wins}{3/3}
\pndef{e13d/cifar100-10t-cil/der/shared/adaml21e-4-vs-adaml25e-4/cilwa/ci}{[$-$1.3, $+$2.8]}
\pndef{e13d/cifar100-10t-cil/der/shared/adaml21e-4-vs-adaml25e-4/cilwa/diff}{$+$0.7}
\pndef{e13d/cifar100-10t-cil/der/shared/adaml21e-4-vs-adaml25e-4/cilwa/hw}{2.0}
\pndef{e13d/cifar100-10t-cil/der/shared/adaml21e-4-vs-adaml25e-4/cilwa/n}{3}
\pndef{e13d/cifar100-10t-cil/der/shared/adaml21e-4-vs-adaml25e-4/cilwa/p}{0.255}
\pndef{e13d/cifar100-10t-cil/der/shared/adaml21e-4-vs-adaml25e-4/cilwa/wins}{2/3}
\pndef{e13d/cifar100-10t-cil/der/shared/adaml21e-4-vs-adaml25e-4/probe/ci}{[$+$3.7, $+$5.9]}
\pndef{e13d/cifar100-10t-cil/der/shared/adaml21e-4-vs-adaml25e-4/probe/diff}{$+$4.8}
\pndef{e13d/cifar100-10t-cil/der/shared/adaml21e-4-vs-adaml25e-4/probe/hw}{1.1}
\pndef{e13d/cifar100-10t-cil/der/shared/adaml21e-4-vs-adaml25e-4/probe/n}{3}
\pndef{e13d/cifar100-10t-cil/der/shared/adaml21e-4-vs-adaml25e-4/probe/p}{0.003}
\pndef{e13d/cifar100-10t-cil/der/shared/adaml21e-4-vs-adaml25e-4/probe/wins}{3/3}
\pndef{e13d/cifar100-10t-cil/der/shared/adaml21e-4-vs-adamw0.05/acc/ci}{[$-$2.2, $-$1.0]}
\pndef{e13d/cifar100-10t-cil/der/shared/adaml21e-4-vs-adamw0.05/acc/diff}{$-$1.6}
\pndef{e13d/cifar100-10t-cil/der/shared/adaml21e-4-vs-adamw0.05/acc/hw}{0.6}
\pndef{e13d/cifar100-10t-cil/der/shared/adaml21e-4-vs-adamw0.05/acc/n}{3}
\pndef{e13d/cifar100-10t-cil/der/shared/adaml21e-4-vs-adamw0.05/acc/p}{0.007}
\pndef{e13d/cifar100-10t-cil/der/shared/adaml21e-4-vs-adamw0.05/acc/wins}{0/3}
\pndef{e13d/cifar100-10t-cil/der/shared/adaml21e-4-vs-adamw0.05/cilunit/ci}{[$-$6.9, $-$2.3]}
\pndef{e13d/cifar100-10t-cil/der/shared/adaml21e-4-vs-adamw0.05/cilunit/diff}{$-$4.6}
\pndef{e13d/cifar100-10t-cil/der/shared/adaml21e-4-vs-adamw0.05/cilunit/hw}{2.3}
\pndef{e13d/cifar100-10t-cil/der/shared/adaml21e-4-vs-adamw0.05/cilunit/n}{3}
\pndef{e13d/cifar100-10t-cil/der/shared/adaml21e-4-vs-adamw0.05/cilunit/p}{0.014}
\pndef{e13d/cifar100-10t-cil/der/shared/adaml21e-4-vs-adamw0.05/cilunit/wins}{0/3}
\pndef{e13d/cifar100-10t-cil/der/shared/adaml21e-4-vs-adamw0.05/cilwa/ci}{[$-$3.9, $+$0.3]}
\pndef{e13d/cifar100-10t-cil/der/shared/adaml21e-4-vs-adamw0.05/cilwa/diff}{$-$1.8}
\pndef{e13d/cifar100-10t-cil/der/shared/adaml21e-4-vs-adamw0.05/cilwa/hw}{2.1}
\pndef{e13d/cifar100-10t-cil/der/shared/adaml21e-4-vs-adamw0.05/cilwa/n}{3}
\pndef{e13d/cifar100-10t-cil/der/shared/adaml21e-4-vs-adamw0.05/cilwa/p}{0.069}
\pndef{e13d/cifar100-10t-cil/der/shared/adaml21e-4-vs-adamw0.05/cilwa/wins}{0/3}
\pndef{e13d/cifar100-10t-cil/der/shared/adaml21e-4-vs-adamw0.05/probe/ci}{[$-$6.0, $-$0.1]}
\pndef{e13d/cifar100-10t-cil/der/shared/adaml21e-4-vs-adamw0.05/probe/diff}{$-$3.1}
\pndef{e13d/cifar100-10t-cil/der/shared/adaml21e-4-vs-adamw0.05/probe/hw}{3.0}
\pndef{e13d/cifar100-10t-cil/der/shared/adaml21e-4-vs-adamw0.05/probe/n}{3}
\pndef{e13d/cifar100-10t-cil/der/shared/adaml21e-4-vs-adamw0.05/probe/p}{0.047}
\pndef{e13d/cifar100-10t-cil/der/shared/adaml21e-4-vs-adamw0.05/probe/wins}{0/3}
\pndef{e13d/cifar100-10t-cil/der/shared/adaml21e-4-vs-sgd1e-4/acc/ci}{[$-$1.6, $-$1.1]}
\pndef{e13d/cifar100-10t-cil/der/shared/adaml21e-4-vs-sgd1e-4/acc/diff}{$-$1.3}
\pndef{e13d/cifar100-10t-cil/der/shared/adaml21e-4-vs-sgd1e-4/acc/hw}{0.3}
\pndef{e13d/cifar100-10t-cil/der/shared/adaml21e-4-vs-sgd1e-4/acc/n}{3}
\pndef{e13d/cifar100-10t-cil/der/shared/adaml21e-4-vs-sgd1e-4/acc/p}{0.002}
\pndef{e13d/cifar100-10t-cil/der/shared/adaml21e-4-vs-sgd1e-4/acc/wins}{0/3}
\pndef{e13d/cifar100-10t-cil/der/shared/adaml21e-4-vs-sgd1e-4/cilunit/ci}{[$-$6.4, $-$4.9]}
\pndef{e13d/cifar100-10t-cil/der/shared/adaml21e-4-vs-sgd1e-4/cilunit/diff}{$-$5.6}
\pndef{e13d/cifar100-10t-cil/der/shared/adaml21e-4-vs-sgd1e-4/cilunit/hw}{0.7}
\pndef{e13d/cifar100-10t-cil/der/shared/adaml21e-4-vs-sgd1e-4/cilunit/n}{3}
\pndef{e13d/cifar100-10t-cil/der/shared/adaml21e-4-vs-sgd1e-4/cilunit/p}{$<$0.001}
\pndef{e13d/cifar100-10t-cil/der/shared/adaml21e-4-vs-sgd1e-4/cilunit/wins}{0/3}
\pndef{e13d/cifar100-10t-cil/der/shared/adaml21e-4-vs-sgd1e-4/cilwa/ci}{[$-$1.7, $-$0.3]}
\pndef{e13d/cifar100-10t-cil/der/shared/adaml21e-4-vs-sgd1e-4/cilwa/diff}{$-$1.0}
\pndef{e13d/cifar100-10t-cil/der/shared/adaml21e-4-vs-sgd1e-4/cilwa/hw}{0.7}
\pndef{e13d/cifar100-10t-cil/der/shared/adaml21e-4-vs-sgd1e-4/cilwa/n}{3}
\pndef{e13d/cifar100-10t-cil/der/shared/adaml21e-4-vs-sgd1e-4/cilwa/p}{0.026}
\pndef{e13d/cifar100-10t-cil/der/shared/adaml21e-4-vs-sgd1e-4/cilwa/wins}{0/3}
\pndef{e13d/cifar100-10t-cil/der/shared/adaml21e-4-vs-sgd1e-4/probe/ci}{[$+$1.7, $+$4.3]}
\pndef{e13d/cifar100-10t-cil/der/shared/adaml21e-4-vs-sgd1e-4/probe/diff}{$+$3.0}
\pndef{e13d/cifar100-10t-cil/der/shared/adaml21e-4-vs-sgd1e-4/probe/hw}{1.3}
\pndef{e13d/cifar100-10t-cil/der/shared/adaml21e-4-vs-sgd1e-4/probe/n}{3}
\pndef{e13d/cifar100-10t-cil/der/shared/adaml21e-4-vs-sgd1e-4/probe/p}{0.010}
\pndef{e13d/cifar100-10t-cil/der/shared/adaml21e-4-vs-sgd1e-4/probe/wins}{3/3}
\pndef{e13d/cifar100-10t-cil/der/shared/adaml25e-4-vs-adam0/acc/ci}{[$-$3.6, $-$1.0]}
\pndef{e13d/cifar100-10t-cil/der/shared/adaml25e-4-vs-adam0/acc/diff}{$-$2.3}
\pndef{e13d/cifar100-10t-cil/der/shared/adaml25e-4-vs-adam0/acc/hw}{1.3}
\pndef{e13d/cifar100-10t-cil/der/shared/adaml25e-4-vs-adam0/acc/n}{3}
\pndef{e13d/cifar100-10t-cil/der/shared/adaml25e-4-vs-adam0/acc/p}{0.017}
\pndef{e13d/cifar100-10t-cil/der/shared/adaml25e-4-vs-adam0/acc/wins}{0/3}
\pndef{e13d/cifar100-10t-cil/der/shared/adaml25e-4-vs-adam0/cilunit/ci}{[$-$9.3, $-$3.4]}
\pndef{e13d/cifar100-10t-cil/der/shared/adaml25e-4-vs-adam0/cilunit/diff}{$-$6.4}
\pndef{e13d/cifar100-10t-cil/der/shared/adaml25e-4-vs-adam0/cilunit/hw}{3.0}
\pndef{e13d/cifar100-10t-cil/der/shared/adaml25e-4-vs-adam0/cilunit/n}{3}
\pndef{e13d/cifar100-10t-cil/der/shared/adaml25e-4-vs-adam0/cilunit/p}{0.012}
\pndef{e13d/cifar100-10t-cil/der/shared/adaml25e-4-vs-adam0/cilunit/wins}{0/3}
\pndef{e13d/cifar100-10t-cil/der/shared/adaml25e-4-vs-adam0/cilwa/ci}{[$-$3.9, $-$0.5]}
\pndef{e13d/cifar100-10t-cil/der/shared/adaml25e-4-vs-adam0/cilwa/diff}{$-$2.2}
\pndef{e13d/cifar100-10t-cil/der/shared/adaml25e-4-vs-adam0/cilwa/hw}{1.7}
\pndef{e13d/cifar100-10t-cil/der/shared/adaml25e-4-vs-adam0/cilwa/n}{3}
\pndef{e13d/cifar100-10t-cil/der/shared/adaml25e-4-vs-adam0/cilwa/p}{0.032}
\pndef{e13d/cifar100-10t-cil/der/shared/adaml25e-4-vs-adam0/cilwa/wins}{0/3}
\pndef{e13d/cifar100-10t-cil/der/shared/adaml25e-4-vs-adam0/probe/ci}{[$-$14.6, $-$0.9]}
\pndef{e13d/cifar100-10t-cil/der/shared/adaml25e-4-vs-adam0/probe/diff}{$-$7.7}
\pndef{e13d/cifar100-10t-cil/der/shared/adaml25e-4-vs-adam0/probe/hw}{6.8}
\pndef{e13d/cifar100-10t-cil/der/shared/adaml25e-4-vs-adam0/probe/n}{3}
\pndef{e13d/cifar100-10t-cil/der/shared/adaml25e-4-vs-adam0/probe/p}{0.039}
\pndef{e13d/cifar100-10t-cil/der/shared/adaml25e-4-vs-adam0/probe/wins}{0/3}
\pndef{e13d/cifar100-10t-cil/der/shared/adaml25e-4-vs-adaml21e-4/acc/ci}{[$-$1.9, $+$0.5]}
\pndef{e13d/cifar100-10t-cil/der/shared/adaml25e-4-vs-adaml21e-4/acc/diff}{$-$0.7}
\pndef{e13d/cifar100-10t-cil/der/shared/adaml25e-4-vs-adaml21e-4/acc/hw}{1.2}
\pndef{e13d/cifar100-10t-cil/der/shared/adaml25e-4-vs-adaml21e-4/acc/n}{3}
\pndef{e13d/cifar100-10t-cil/der/shared/adaml25e-4-vs-adaml21e-4/acc/p}{0.140}
\pndef{e13d/cifar100-10t-cil/der/shared/adaml25e-4-vs-adaml21e-4/acc/wins}{0/3}
\pndef{e13d/cifar100-10t-cil/der/shared/adaml25e-4-vs-adaml21e-4/cilunit/ci}{[$-$3.5, $-$1.0]}
\pndef{e13d/cifar100-10t-cil/der/shared/adaml25e-4-vs-adaml21e-4/cilunit/diff}{$-$2.2}
\pndef{e13d/cifar100-10t-cil/der/shared/adaml25e-4-vs-adaml21e-4/cilunit/hw}{1.2}
\pndef{e13d/cifar100-10t-cil/der/shared/adaml25e-4-vs-adaml21e-4/cilunit/n}{3}
\pndef{e13d/cifar100-10t-cil/der/shared/adaml25e-4-vs-adaml21e-4/cilunit/p}{0.017}
\pndef{e13d/cifar100-10t-cil/der/shared/adaml25e-4-vs-adaml21e-4/cilunit/wins}{0/3}
\pndef{e13d/cifar100-10t-cil/der/shared/adaml25e-4-vs-adaml21e-4/cilwa/ci}{[$-$2.8, $+$1.3]}
\pndef{e13d/cifar100-10t-cil/der/shared/adaml25e-4-vs-adaml21e-4/cilwa/diff}{$-$0.7}
\pndef{e13d/cifar100-10t-cil/der/shared/adaml25e-4-vs-adaml21e-4/cilwa/hw}{2.0}
\pndef{e13d/cifar100-10t-cil/der/shared/adaml25e-4-vs-adaml21e-4/cilwa/n}{3}
\pndef{e13d/cifar100-10t-cil/der/shared/adaml25e-4-vs-adaml21e-4/cilwa/p}{0.255}
\pndef{e13d/cifar100-10t-cil/der/shared/adaml25e-4-vs-adaml21e-4/cilwa/wins}{1/3}
\pndef{e13d/cifar100-10t-cil/der/shared/adaml25e-4-vs-adaml21e-4/probe/ci}{[$-$5.9, $-$3.7]}
\pndef{e13d/cifar100-10t-cil/der/shared/adaml25e-4-vs-adaml21e-4/probe/diff}{$-$4.8}
\pndef{e13d/cifar100-10t-cil/der/shared/adaml25e-4-vs-adaml21e-4/probe/hw}{1.1}
\pndef{e13d/cifar100-10t-cil/der/shared/adaml25e-4-vs-adaml21e-4/probe/n}{3}
\pndef{e13d/cifar100-10t-cil/der/shared/adaml25e-4-vs-adaml21e-4/probe/p}{0.003}
\pndef{e13d/cifar100-10t-cil/der/shared/adaml25e-4-vs-adaml21e-4/probe/wins}{0/3}
\pndef{e13d/cifar100-10t-cil/der/shared/adaml25e-4-vs-adamw0.05/acc/ci}{[$-$3.9, $-$0.7]}
\pndef{e13d/cifar100-10t-cil/der/shared/adaml25e-4-vs-adamw0.05/acc/diff}{$-$2.3}
\pndef{e13d/cifar100-10t-cil/der/shared/adaml25e-4-vs-adamw0.05/acc/hw}{1.6}
\pndef{e13d/cifar100-10t-cil/der/shared/adaml25e-4-vs-adamw0.05/acc/n}{3}
\pndef{e13d/cifar100-10t-cil/der/shared/adaml25e-4-vs-adamw0.05/acc/p}{0.025}
\pndef{e13d/cifar100-10t-cil/der/shared/adaml25e-4-vs-adamw0.05/acc/wins}{0/3}
\pndef{e13d/cifar100-10t-cil/der/shared/adaml25e-4-vs-adamw0.05/cilunit/ci}{[$-$8.7, $-$5.0]}
\pndef{e13d/cifar100-10t-cil/der/shared/adaml25e-4-vs-adamw0.05/cilunit/diff}{$-$6.8}
\pndef{e13d/cifar100-10t-cil/der/shared/adaml25e-4-vs-adamw0.05/cilunit/hw}{1.8}
\pndef{e13d/cifar100-10t-cil/der/shared/adaml25e-4-vs-adamw0.05/cilunit/n}{3}
\pndef{e13d/cifar100-10t-cil/der/shared/adaml25e-4-vs-adamw0.05/cilunit/p}{0.004}
\pndef{e13d/cifar100-10t-cil/der/shared/adaml25e-4-vs-adamw0.05/cilunit/wins}{0/3}
\pndef{e13d/cifar100-10t-cil/der/shared/adaml25e-4-vs-adamw0.05/cilwa/ci}{[$-$3.3, $-$1.8]}
\pndef{e13d/cifar100-10t-cil/der/shared/adaml25e-4-vs-adamw0.05/cilwa/diff}{$-$2.5}
\pndef{e13d/cifar100-10t-cil/der/shared/adaml25e-4-vs-adamw0.05/cilwa/hw}{0.7}
\pndef{e13d/cifar100-10t-cil/der/shared/adaml25e-4-vs-adamw0.05/cilwa/n}{3}
\pndef{e13d/cifar100-10t-cil/der/shared/adaml25e-4-vs-adamw0.05/cilwa/p}{0.005}
\pndef{e13d/cifar100-10t-cil/der/shared/adaml25e-4-vs-adamw0.05/cilwa/wins}{0/3}
\pndef{e13d/cifar100-10t-cil/der/shared/adaml25e-4-vs-adamw0.05/probe/ci}{[$-$11.8, $-$3.9]}
\pndef{e13d/cifar100-10t-cil/der/shared/adaml25e-4-vs-adamw0.05/probe/diff}{$-$7.9}
\pndef{e13d/cifar100-10t-cil/der/shared/adaml25e-4-vs-adamw0.05/probe/hw}{4.0}
\pndef{e13d/cifar100-10t-cil/der/shared/adaml25e-4-vs-adamw0.05/probe/n}{3}
\pndef{e13d/cifar100-10t-cil/der/shared/adaml25e-4-vs-adamw0.05/probe/p}{0.014}
\pndef{e13d/cifar100-10t-cil/der/shared/adaml25e-4-vs-adamw0.05/probe/wins}{0/3}
\pndef{e13d/cifar100-10t-cil/der/shared/adaml25e-4-vs-sgd1e-4/acc/ci}{[$-$3.3, $-$0.7]}
\pndef{e13d/cifar100-10t-cil/der/shared/adaml25e-4-vs-sgd1e-4/acc/diff}{$-$2.0}
\pndef{e13d/cifar100-10t-cil/der/shared/adaml25e-4-vs-sgd1e-4/acc/hw}{1.3}
\pndef{e13d/cifar100-10t-cil/der/shared/adaml25e-4-vs-sgd1e-4/acc/n}{3}
\pndef{e13d/cifar100-10t-cil/der/shared/adaml25e-4-vs-sgd1e-4/acc/p}{0.022}
\pndef{e13d/cifar100-10t-cil/der/shared/adaml25e-4-vs-sgd1e-4/acc/wins}{0/3}
\pndef{e13d/cifar100-10t-cil/der/shared/adaml25e-4-vs-sgd1e-4/cilunit/ci}{[$-$9.8, $-$5.9]}
\pndef{e13d/cifar100-10t-cil/der/shared/adaml25e-4-vs-sgd1e-4/cilunit/diff}{$-$7.8}
\pndef{e13d/cifar100-10t-cil/der/shared/adaml25e-4-vs-sgd1e-4/cilunit/hw}{2.0}
\pndef{e13d/cifar100-10t-cil/der/shared/adaml25e-4-vs-sgd1e-4/cilunit/n}{3}
\pndef{e13d/cifar100-10t-cil/der/shared/adaml25e-4-vs-sgd1e-4/cilunit/p}{0.003}
\pndef{e13d/cifar100-10t-cil/der/shared/adaml25e-4-vs-sgd1e-4/cilunit/wins}{0/3}
\pndef{e13d/cifar100-10t-cil/der/shared/adaml25e-4-vs-sgd1e-4/cilwa/ci}{[$-$3.3, $-$0.2]}
\pndef{e13d/cifar100-10t-cil/der/shared/adaml25e-4-vs-sgd1e-4/cilwa/diff}{$-$1.8}
\pndef{e13d/cifar100-10t-cil/der/shared/adaml25e-4-vs-sgd1e-4/cilwa/hw}{1.6}
\pndef{e13d/cifar100-10t-cil/der/shared/adaml25e-4-vs-sgd1e-4/cilwa/n}{3}
\pndef{e13d/cifar100-10t-cil/der/shared/adaml25e-4-vs-sgd1e-4/cilwa/p}{0.040}
\pndef{e13d/cifar100-10t-cil/der/shared/adaml25e-4-vs-sgd1e-4/cilwa/wins}{0/3}
\pndef{e13d/cifar100-10t-cil/der/shared/adaml25e-4-vs-sgd1e-4/probe/ci}{[$-$4.2, $+$0.5]}
\pndef{e13d/cifar100-10t-cil/der/shared/adaml25e-4-vs-sgd1e-4/probe/diff}{$-$1.8}
\pndef{e13d/cifar100-10t-cil/der/shared/adaml25e-4-vs-sgd1e-4/probe/hw}{2.4}
\pndef{e13d/cifar100-10t-cil/der/shared/adaml25e-4-vs-sgd1e-4/probe/n}{3}
\pndef{e13d/cifar100-10t-cil/der/shared/adaml25e-4-vs-sgd1e-4/probe/p}{0.080}
\pndef{e13d/cifar100-10t-cil/der/shared/adaml25e-4-vs-sgd1e-4/probe/wins}{0/3}
\pndef{e13d/cifar100-10t-cil/der/shared/adamw0.05-vs-adam0/acc/ci}{[$-$0.4, $+$0.4]}
\pndef{e13d/cifar100-10t-cil/der/shared/adamw0.05-vs-adam0/acc/diff}{0.0}
\pndef{e13d/cifar100-10t-cil/der/shared/adamw0.05-vs-adam0/acc/hw}{0.4}
\pndef{e13d/cifar100-10t-cil/der/shared/adamw0.05-vs-adam0/acc/n}{3}
\pndef{e13d/cifar100-10t-cil/der/shared/adamw0.05-vs-adam0/acc/p}{0.945}
\pndef{e13d/cifar100-10t-cil/der/shared/adamw0.05-vs-adam0/acc/wins}{1/3}
\pndef{e13d/cifar100-10t-cil/der/shared/adamw0.05-vs-adam0/cilunit/ci}{[$-$1.9, $+$2.8]}
\pndef{e13d/cifar100-10t-cil/der/shared/adamw0.05-vs-adam0/cilunit/diff}{$+$0.5}
\pndef{e13d/cifar100-10t-cil/der/shared/adamw0.05-vs-adam0/cilunit/hw}{2.4}
\pndef{e13d/cifar100-10t-cil/der/shared/adamw0.05-vs-adam0/cilunit/n}{3}
\pndef{e13d/cifar100-10t-cil/der/shared/adamw0.05-vs-adam0/cilunit/p}{0.493}
\pndef{e13d/cifar100-10t-cil/der/shared/adamw0.05-vs-adam0/cilunit/wins}{2/3}
\pndef{e13d/cifar100-10t-cil/der/shared/adamw0.05-vs-adam0/cilwa/ci}{[$-$0.6, $+$1.3]}
\pndef{e13d/cifar100-10t-cil/der/shared/adamw0.05-vs-adam0/cilwa/diff}{$+$0.3}
\pndef{e13d/cifar100-10t-cil/der/shared/adamw0.05-vs-adam0/cilwa/hw}{1.0}
\pndef{e13d/cifar100-10t-cil/der/shared/adamw0.05-vs-adam0/cilwa/n}{3}
\pndef{e13d/cifar100-10t-cil/der/shared/adamw0.05-vs-adam0/cilwa/p}{0.274}
\pndef{e13d/cifar100-10t-cil/der/shared/adamw0.05-vs-adam0/cilwa/wins}{3/3}
\pndef{e13d/cifar100-10t-cil/der/shared/adamw0.05-vs-adam0/probe/ci}{[$-$3.0, $+$3.2]}
\pndef{e13d/cifar100-10t-cil/der/shared/adamw0.05-vs-adam0/probe/diff}{$+$0.1}
\pndef{e13d/cifar100-10t-cil/der/shared/adamw0.05-vs-adam0/probe/hw}{3.1}
\pndef{e13d/cifar100-10t-cil/der/shared/adamw0.05-vs-adam0/probe/n}{3}
\pndef{e13d/cifar100-10t-cil/der/shared/adamw0.05-vs-adam0/probe/p}{0.895}
\pndef{e13d/cifar100-10t-cil/der/shared/adamw0.05-vs-adam0/probe/wins}{2/3}
\pndef{e13d/cifar100-10t-cil/der/shared/adamw0.05-vs-adaml21e-4/acc/ci}{[$+$1.0, $+$2.2]}
\pndef{e13d/cifar100-10t-cil/der/shared/adamw0.05-vs-adaml21e-4/acc/diff}{$+$1.6}
\pndef{e13d/cifar100-10t-cil/der/shared/adamw0.05-vs-adaml21e-4/acc/hw}{0.6}
\pndef{e13d/cifar100-10t-cil/der/shared/adamw0.05-vs-adaml21e-4/acc/n}{3}
\pndef{e13d/cifar100-10t-cil/der/shared/adamw0.05-vs-adaml21e-4/acc/p}{0.007}
\pndef{e13d/cifar100-10t-cil/der/shared/adamw0.05-vs-adaml21e-4/acc/wins}{3/3}
\pndef{e13d/cifar100-10t-cil/der/shared/adamw0.05-vs-adaml21e-4/cilunit/ci}{[$+$2.3, $+$6.9]}
\pndef{e13d/cifar100-10t-cil/der/shared/adamw0.05-vs-adaml21e-4/cilunit/diff}{$+$4.6}
\pndef{e13d/cifar100-10t-cil/der/shared/adamw0.05-vs-adaml21e-4/cilunit/hw}{2.3}
\pndef{e13d/cifar100-10t-cil/der/shared/adamw0.05-vs-adaml21e-4/cilunit/n}{3}
\pndef{e13d/cifar100-10t-cil/der/shared/adamw0.05-vs-adaml21e-4/cilunit/p}{0.014}
\pndef{e13d/cifar100-10t-cil/der/shared/adamw0.05-vs-adaml21e-4/cilunit/wins}{3/3}
\pndef{e13d/cifar100-10t-cil/der/shared/adamw0.05-vs-adaml21e-4/cilwa/ci}{[$-$0.3, $+$3.9]}
\pndef{e13d/cifar100-10t-cil/der/shared/adamw0.05-vs-adaml21e-4/cilwa/diff}{$+$1.8}
\pndef{e13d/cifar100-10t-cil/der/shared/adamw0.05-vs-adaml21e-4/cilwa/hw}{2.1}
\pndef{e13d/cifar100-10t-cil/der/shared/adamw0.05-vs-adaml21e-4/cilwa/n}{3}
\pndef{e13d/cifar100-10t-cil/der/shared/adamw0.05-vs-adaml21e-4/cilwa/p}{0.069}
\pndef{e13d/cifar100-10t-cil/der/shared/adamw0.05-vs-adaml21e-4/cilwa/wins}{3/3}
\pndef{e13d/cifar100-10t-cil/der/shared/adamw0.05-vs-adaml21e-4/probe/ci}{[$+$0.1, $+$6.0]}
\pndef{e13d/cifar100-10t-cil/der/shared/adamw0.05-vs-adaml21e-4/probe/diff}{$+$3.1}
\pndef{e13d/cifar100-10t-cil/der/shared/adamw0.05-vs-adaml21e-4/probe/hw}{3.0}
\pndef{e13d/cifar100-10t-cil/der/shared/adamw0.05-vs-adaml21e-4/probe/n}{3}
\pndef{e13d/cifar100-10t-cil/der/shared/adamw0.05-vs-adaml21e-4/probe/p}{0.047}
\pndef{e13d/cifar100-10t-cil/der/shared/adamw0.05-vs-adaml21e-4/probe/wins}{3/3}
\pndef{e13d/cifar100-10t-cil/der/shared/adamw0.05-vs-adaml25e-4/acc/ci}{[$+$0.7, $+$3.9]}
\pndef{e13d/cifar100-10t-cil/der/shared/adamw0.05-vs-adaml25e-4/acc/diff}{$+$2.3}
\pndef{e13d/cifar100-10t-cil/der/shared/adamw0.05-vs-adaml25e-4/acc/hw}{1.6}
\pndef{e13d/cifar100-10t-cil/der/shared/adamw0.05-vs-adaml25e-4/acc/n}{3}
\pndef{e13d/cifar100-10t-cil/der/shared/adamw0.05-vs-adaml25e-4/acc/p}{0.025}
\pndef{e13d/cifar100-10t-cil/der/shared/adamw0.05-vs-adaml25e-4/acc/wins}{3/3}
\pndef{e13d/cifar100-10t-cil/der/shared/adamw0.05-vs-adaml25e-4/cilunit/ci}{[$+$5.0, $+$8.7]}
\pndef{e13d/cifar100-10t-cil/der/shared/adamw0.05-vs-adaml25e-4/cilunit/diff}{$+$6.8}
\pndef{e13d/cifar100-10t-cil/der/shared/adamw0.05-vs-adaml25e-4/cilunit/hw}{1.8}
\pndef{e13d/cifar100-10t-cil/der/shared/adamw0.05-vs-adaml25e-4/cilunit/n}{3}
\pndef{e13d/cifar100-10t-cil/der/shared/adamw0.05-vs-adaml25e-4/cilunit/p}{0.004}
\pndef{e13d/cifar100-10t-cil/der/shared/adamw0.05-vs-adaml25e-4/cilunit/wins}{3/3}
\pndef{e13d/cifar100-10t-cil/der/shared/adamw0.05-vs-adaml25e-4/cilwa/ci}{[$+$1.8, $+$3.3]}
\pndef{e13d/cifar100-10t-cil/der/shared/adamw0.05-vs-adaml25e-4/cilwa/diff}{$+$2.5}
\pndef{e13d/cifar100-10t-cil/der/shared/adamw0.05-vs-adaml25e-4/cilwa/hw}{0.7}
\pndef{e13d/cifar100-10t-cil/der/shared/adamw0.05-vs-adaml25e-4/cilwa/n}{3}
\pndef{e13d/cifar100-10t-cil/der/shared/adamw0.05-vs-adaml25e-4/cilwa/p}{0.005}
\pndef{e13d/cifar100-10t-cil/der/shared/adamw0.05-vs-adaml25e-4/cilwa/wins}{3/3}
\pndef{e13d/cifar100-10t-cil/der/shared/adamw0.05-vs-adaml25e-4/probe/ci}{[$+$3.9, $+$11.8]}
\pndef{e13d/cifar100-10t-cil/der/shared/adamw0.05-vs-adaml25e-4/probe/diff}{$+$7.9}
\pndef{e13d/cifar100-10t-cil/der/shared/adamw0.05-vs-adaml25e-4/probe/hw}{4.0}
\pndef{e13d/cifar100-10t-cil/der/shared/adamw0.05-vs-adaml25e-4/probe/n}{3}
\pndef{e13d/cifar100-10t-cil/der/shared/adamw0.05-vs-adaml25e-4/probe/p}{0.014}
\pndef{e13d/cifar100-10t-cil/der/shared/adamw0.05-vs-adaml25e-4/probe/wins}{3/3}
\pndef{e13d/cifar100-10t-cil/der/shared/adamw0.05-vs-sgd1e-4/acc/ci}{[0.0, $+$0.7]}
\pndef{e13d/cifar100-10t-cil/der/shared/adamw0.05-vs-sgd1e-4/acc/diff}{$+$0.3}
\pndef{e13d/cifar100-10t-cil/der/shared/adamw0.05-vs-sgd1e-4/acc/hw}{0.3}
\pndef{e13d/cifar100-10t-cil/der/shared/adamw0.05-vs-sgd1e-4/acc/n}{3}
\pndef{e13d/cifar100-10t-cil/der/shared/adamw0.05-vs-sgd1e-4/acc/p}{0.058}
\pndef{e13d/cifar100-10t-cil/der/shared/adamw0.05-vs-sgd1e-4/acc/wins}{3/3}
\pndef{e13d/cifar100-10t-cil/der/shared/adamw0.05-vs-sgd1e-4/cilunit/ci}{[$-$3.9, $+$1.9]}
\pndef{e13d/cifar100-10t-cil/der/shared/adamw0.05-vs-sgd1e-4/cilunit/diff}{$-$1.0}
\pndef{e13d/cifar100-10t-cil/der/shared/adamw0.05-vs-sgd1e-4/cilunit/hw}{2.9}
\pndef{e13d/cifar100-10t-cil/der/shared/adamw0.05-vs-sgd1e-4/cilunit/n}{3}
\pndef{e13d/cifar100-10t-cil/der/shared/adamw0.05-vs-sgd1e-4/cilunit/p}{0.263}
\pndef{e13d/cifar100-10t-cil/der/shared/adamw0.05-vs-sgd1e-4/cilunit/wins}{0/3}
\pndef{e13d/cifar100-10t-cil/der/shared/adamw0.05-vs-sgd1e-4/cilwa/ci}{[$-$0.7, $+$2.2]}
\pndef{e13d/cifar100-10t-cil/der/shared/adamw0.05-vs-sgd1e-4/cilwa/diff}{$+$0.8}
\pndef{e13d/cifar100-10t-cil/der/shared/adamw0.05-vs-sgd1e-4/cilwa/hw}{1.5}
\pndef{e13d/cifar100-10t-cil/der/shared/adamw0.05-vs-sgd1e-4/cilwa/n}{3}
\pndef{e13d/cifar100-10t-cil/der/shared/adamw0.05-vs-sgd1e-4/cilwa/p}{0.158}
\pndef{e13d/cifar100-10t-cil/der/shared/adamw0.05-vs-sgd1e-4/cilwa/wins}{3/3}
\pndef{e13d/cifar100-10t-cil/der/shared/adamw0.05-vs-sgd1e-4/probe/ci}{[$+$4.1, $+$7.9]}
\pndef{e13d/cifar100-10t-cil/der/shared/adamw0.05-vs-sgd1e-4/probe/diff}{$+$6.0}
\pndef{e13d/cifar100-10t-cil/der/shared/adamw0.05-vs-sgd1e-4/probe/hw}{1.9}
\pndef{e13d/cifar100-10t-cil/der/shared/adamw0.05-vs-sgd1e-4/probe/n}{3}
\pndef{e13d/cifar100-10t-cil/der/shared/adamw0.05-vs-sgd1e-4/probe/p}{0.005}
\pndef{e13d/cifar100-10t-cil/der/shared/adamw0.05-vs-sgd1e-4/probe/wins}{3/3}
\pndef{e13d/cifar100-10t-cil/der/shared_reinit/adaml21e-4-vs-adam0/acc/ci}{[$-$0.1, $+$0.3]}
\pndef{e13d/cifar100-10t-cil/der/shared_reinit/adaml21e-4-vs-adam0/acc/diff}{$+$0.1}
\pndef{e13d/cifar100-10t-cil/der/shared_reinit/adaml21e-4-vs-adam0/acc/hw}{0.2}
\pndef{e13d/cifar100-10t-cil/der/shared_reinit/adaml21e-4-vs-adam0/acc/n}{3}
\pndef{e13d/cifar100-10t-cil/der/shared_reinit/adaml21e-4-vs-adam0/acc/p}{0.140}
\pndef{e13d/cifar100-10t-cil/der/shared_reinit/adaml21e-4-vs-adam0/acc/wins}{3/3}
\pndef{e13d/cifar100-10t-cil/der/shared_reinit/adaml21e-4-vs-adam0/cilunit/ci}{[$-$5.8, $-$0.1]}
\pndef{e13d/cifar100-10t-cil/der/shared_reinit/adaml21e-4-vs-adam0/cilunit/diff}{$-$2.9}
\pndef{e13d/cifar100-10t-cil/der/shared_reinit/adaml21e-4-vs-adam0/cilunit/hw}{2.8}
\pndef{e13d/cifar100-10t-cil/der/shared_reinit/adaml21e-4-vs-adam0/cilunit/n}{3}
\pndef{e13d/cifar100-10t-cil/der/shared_reinit/adaml21e-4-vs-adam0/cilunit/p}{0.047}
\pndef{e13d/cifar100-10t-cil/der/shared_reinit/adaml21e-4-vs-adam0/cilunit/wins}{0/3}
\pndef{e13d/cifar100-10t-cil/der/shared_reinit/adaml21e-4-vs-adam0/cilwa/ci}{[$-$0.7, $+$0.4]}
\pndef{e13d/cifar100-10t-cil/der/shared_reinit/adaml21e-4-vs-adam0/cilwa/diff}{$-$0.2}
\pndef{e13d/cifar100-10t-cil/der/shared_reinit/adaml21e-4-vs-adam0/cilwa/hw}{0.5}
\pndef{e13d/cifar100-10t-cil/der/shared_reinit/adaml21e-4-vs-adam0/cilwa/n}{3}
\pndef{e13d/cifar100-10t-cil/der/shared_reinit/adaml21e-4-vs-adam0/cilwa/p}{0.319}
\pndef{e13d/cifar100-10t-cil/der/shared_reinit/adaml21e-4-vs-adam0/cilwa/wins}{1/3}
\pndef{e13d/cifar100-10t-cil/der/shared_reinit/adaml21e-4-vs-adam0/probe/ci}{[$-$1.9, $+$0.2]}
\pndef{e13d/cifar100-10t-cil/der/shared_reinit/adaml21e-4-vs-adam0/probe/diff}{$-$0.8}
\pndef{e13d/cifar100-10t-cil/der/shared_reinit/adaml21e-4-vs-adam0/probe/hw}{1.0}
\pndef{e13d/cifar100-10t-cil/der/shared_reinit/adaml21e-4-vs-adam0/probe/n}{3}
\pndef{e13d/cifar100-10t-cil/der/shared_reinit/adaml21e-4-vs-adam0/probe/p}{0.080}
\pndef{e13d/cifar100-10t-cil/der/shared_reinit/adaml21e-4-vs-adam0/probe/wins}{0/3}
\pndef{e13d/cifar100-10t-cil/der/shared_reinit/adaml21e-4-vs-adaml25e-4/acc/ci}{[$+$1.3, $+$1.4]}
\pndef{e13d/cifar100-10t-cil/der/shared_reinit/adaml21e-4-vs-adaml25e-4/acc/diff}{$+$1.3}
\pndef{e13d/cifar100-10t-cil/der/shared_reinit/adaml21e-4-vs-adaml25e-4/acc/hw}{0.1}
\pndef{e13d/cifar100-10t-cil/der/shared_reinit/adaml21e-4-vs-adaml25e-4/acc/n}{3}
\pndef{e13d/cifar100-10t-cil/der/shared_reinit/adaml21e-4-vs-adaml25e-4/acc/p}{$<$0.001}
\pndef{e13d/cifar100-10t-cil/der/shared_reinit/adaml21e-4-vs-adaml25e-4/acc/wins}{3/3}
\pndef{e13d/cifar100-10t-cil/der/shared_reinit/adaml21e-4-vs-adaml25e-4/cilunit/ci}{[0.0, $+$7.0]}
\pndef{e13d/cifar100-10t-cil/der/shared_reinit/adaml21e-4-vs-adaml25e-4/cilunit/diff}{$+$3.5}
\pndef{e13d/cifar100-10t-cil/der/shared_reinit/adaml21e-4-vs-adaml25e-4/cilunit/hw}{3.5}
\pndef{e13d/cifar100-10t-cil/der/shared_reinit/adaml21e-4-vs-adaml25e-4/cilunit/n}{3}
\pndef{e13d/cifar100-10t-cil/der/shared_reinit/adaml21e-4-vs-adaml25e-4/cilunit/p}{0.050}
\pndef{e13d/cifar100-10t-cil/der/shared_reinit/adaml21e-4-vs-adaml25e-4/cilunit/wins}{3/3}
\pndef{e13d/cifar100-10t-cil/der/shared_reinit/adaml21e-4-vs-adaml25e-4/cilwa/ci}{[$-$1.9, $+$4.2]}
\pndef{e13d/cifar100-10t-cil/der/shared_reinit/adaml21e-4-vs-adaml25e-4/cilwa/diff}{$+$1.2}
\pndef{e13d/cifar100-10t-cil/der/shared_reinit/adaml21e-4-vs-adaml25e-4/cilwa/hw}{3.0}
\pndef{e13d/cifar100-10t-cil/der/shared_reinit/adaml21e-4-vs-adaml25e-4/cilwa/n}{3}
\pndef{e13d/cifar100-10t-cil/der/shared_reinit/adaml21e-4-vs-adaml25e-4/cilwa/p}{0.240}
\pndef{e13d/cifar100-10t-cil/der/shared_reinit/adaml21e-4-vs-adaml25e-4/cilwa/wins}{2/3}
\pndef{e13d/cifar100-10t-cil/der/shared_reinit/adaml21e-4-vs-adaml25e-4/probe/ci}{[$+$2.0, $+$7.8]}
\pndef{e13d/cifar100-10t-cil/der/shared_reinit/adaml21e-4-vs-adaml25e-4/probe/diff}{$+$4.9}
\pndef{e13d/cifar100-10t-cil/der/shared_reinit/adaml21e-4-vs-adaml25e-4/probe/hw}{2.9}
\pndef{e13d/cifar100-10t-cil/der/shared_reinit/adaml21e-4-vs-adaml25e-4/probe/n}{3}
\pndef{e13d/cifar100-10t-cil/der/shared_reinit/adaml21e-4-vs-adaml25e-4/probe/p}{0.019}
\pndef{e13d/cifar100-10t-cil/der/shared_reinit/adaml21e-4-vs-adaml25e-4/probe/wins}{3/3}
\pndef{e13d/cifar100-10t-cil/der/shared_reinit/adaml21e-4-vs-adamw0.05/acc/ci}{[$+$0.1, $+$0.2]}
\pndef{e13d/cifar100-10t-cil/der/shared_reinit/adaml21e-4-vs-adamw0.05/acc/diff}{$+$0.2}
\pndef{e13d/cifar100-10t-cil/der/shared_reinit/adaml21e-4-vs-adamw0.05/acc/hw}{0.0}
\pndef{e13d/cifar100-10t-cil/der/shared_reinit/adaml21e-4-vs-adamw0.05/acc/n}{3}
\pndef{e13d/cifar100-10t-cil/der/shared_reinit/adaml21e-4-vs-adamw0.05/acc/p}{0.005}
\pndef{e13d/cifar100-10t-cil/der/shared_reinit/adaml21e-4-vs-adamw0.05/acc/wins}{3/3}
\pndef{e13d/cifar100-10t-cil/der/shared_reinit/adaml21e-4-vs-adamw0.05/cilunit/ci}{[$-$4.7, $-$1.4]}
\pndef{e13d/cifar100-10t-cil/der/shared_reinit/adaml21e-4-vs-adamw0.05/cilunit/diff}{$-$3.1}
\pndef{e13d/cifar100-10t-cil/der/shared_reinit/adaml21e-4-vs-adamw0.05/cilunit/hw}{1.6}
\pndef{e13d/cifar100-10t-cil/der/shared_reinit/adaml21e-4-vs-adamw0.05/cilunit/n}{3}
\pndef{e13d/cifar100-10t-cil/der/shared_reinit/adaml21e-4-vs-adamw0.05/cilunit/p}{0.015}
\pndef{e13d/cifar100-10t-cil/der/shared_reinit/adaml21e-4-vs-adamw0.05/cilunit/wins}{0/3}
\pndef{e13d/cifar100-10t-cil/der/shared_reinit/adaml21e-4-vs-adamw0.05/cilwa/ci}{[$-$1.1, $+$0.6]}
\pndef{e13d/cifar100-10t-cil/der/shared_reinit/adaml21e-4-vs-adamw0.05/cilwa/diff}{$-$0.3}
\pndef{e13d/cifar100-10t-cil/der/shared_reinit/adaml21e-4-vs-adamw0.05/cilwa/hw}{0.8}
\pndef{e13d/cifar100-10t-cil/der/shared_reinit/adaml21e-4-vs-adamw0.05/cilwa/n}{3}
\pndef{e13d/cifar100-10t-cil/der/shared_reinit/adaml21e-4-vs-adamw0.05/cilwa/p}{0.316}
\pndef{e13d/cifar100-10t-cil/der/shared_reinit/adaml21e-4-vs-adamw0.05/cilwa/wins}{1/3}
\pndef{e13d/cifar100-10t-cil/der/shared_reinit/adaml21e-4-vs-adamw0.05/probe/ci}{[$-$1.7, $+$0.4]}
\pndef{e13d/cifar100-10t-cil/der/shared_reinit/adaml21e-4-vs-adamw0.05/probe/diff}{$-$0.6}
\pndef{e13d/cifar100-10t-cil/der/shared_reinit/adaml21e-4-vs-adamw0.05/probe/hw}{1.0}
\pndef{e13d/cifar100-10t-cil/der/shared_reinit/adaml21e-4-vs-adamw0.05/probe/n}{3}
\pndef{e13d/cifar100-10t-cil/der/shared_reinit/adaml21e-4-vs-adamw0.05/probe/p}{0.130}
\pndef{e13d/cifar100-10t-cil/der/shared_reinit/adaml21e-4-vs-adamw0.05/probe/wins}{0/3}
\pndef{e13d/cifar100-10t-cil/der/shared_reinit/adaml21e-4-vs-sgd1e-4/acc/ci}{[$+$0.1, $+$0.6]}
\pndef{e13d/cifar100-10t-cil/der/shared_reinit/adaml21e-4-vs-sgd1e-4/acc/diff}{$+$0.4}
\pndef{e13d/cifar100-10t-cil/der/shared_reinit/adaml21e-4-vs-sgd1e-4/acc/hw}{0.3}
\pndef{e13d/cifar100-10t-cil/der/shared_reinit/adaml21e-4-vs-sgd1e-4/acc/n}{3}
\pndef{e13d/cifar100-10t-cil/der/shared_reinit/adaml21e-4-vs-sgd1e-4/acc/p}{0.025}
\pndef{e13d/cifar100-10t-cil/der/shared_reinit/adaml21e-4-vs-sgd1e-4/acc/wins}{3/3}
\pndef{e13d/cifar100-10t-cil/der/shared_reinit/adaml21e-4-vs-sgd1e-4/cilunit/ci}{[$-$6.1, $-$1.7]}
\pndef{e13d/cifar100-10t-cil/der/shared_reinit/adaml21e-4-vs-sgd1e-4/cilunit/diff}{$-$3.9}
\pndef{e13d/cifar100-10t-cil/der/shared_reinit/adaml21e-4-vs-sgd1e-4/cilunit/hw}{2.2}
\pndef{e13d/cifar100-10t-cil/der/shared_reinit/adaml21e-4-vs-sgd1e-4/cilunit/n}{3}
\pndef{e13d/cifar100-10t-cil/der/shared_reinit/adaml21e-4-vs-sgd1e-4/cilunit/p}{0.017}
\pndef{e13d/cifar100-10t-cil/der/shared_reinit/adaml21e-4-vs-sgd1e-4/cilunit/wins}{0/3}
\pndef{e13d/cifar100-10t-cil/der/shared_reinit/adaml21e-4-vs-sgd1e-4/cilwa/ci}{[$+$0.1, $+$0.3]}
\pndef{e13d/cifar100-10t-cil/der/shared_reinit/adaml21e-4-vs-sgd1e-4/cilwa/diff}{$+$0.2}
\pndef{e13d/cifar100-10t-cil/der/shared_reinit/adaml21e-4-vs-sgd1e-4/cilwa/hw}{0.1}
\pndef{e13d/cifar100-10t-cil/der/shared_reinit/adaml21e-4-vs-sgd1e-4/cilwa/n}{3}
\pndef{e13d/cifar100-10t-cil/der/shared_reinit/adaml21e-4-vs-sgd1e-4/cilwa/p}{0.015}
\pndef{e13d/cifar100-10t-cil/der/shared_reinit/adaml21e-4-vs-sgd1e-4/cilwa/wins}{3/3}
\pndef{e13d/cifar100-10t-cil/der/shared_reinit/adaml21e-4-vs-sgd1e-4/probe/ci}{[$+$3.9, $+$6.7]}
\pndef{e13d/cifar100-10t-cil/der/shared_reinit/adaml21e-4-vs-sgd1e-4/probe/diff}{$+$5.3}
\pndef{e13d/cifar100-10t-cil/der/shared_reinit/adaml21e-4-vs-sgd1e-4/probe/hw}{1.4}
\pndef{e13d/cifar100-10t-cil/der/shared_reinit/adaml21e-4-vs-sgd1e-4/probe/n}{3}
\pndef{e13d/cifar100-10t-cil/der/shared_reinit/adaml21e-4-vs-sgd1e-4/probe/p}{0.004}
\pndef{e13d/cifar100-10t-cil/der/shared_reinit/adaml21e-4-vs-sgd1e-4/probe/wins}{3/3}
\pndef{e13d/cifar100-10t-cil/der/shared_reinit/adaml25e-4-vs-adam0/acc/ci}{[$-$1.5, $-$0.9]}
\pndef{e13d/cifar100-10t-cil/der/shared_reinit/adaml25e-4-vs-adam0/acc/diff}{$-$1.2}
\pndef{e13d/cifar100-10t-cil/der/shared_reinit/adaml25e-4-vs-adam0/acc/hw}{0.3}
\pndef{e13d/cifar100-10t-cil/der/shared_reinit/adaml25e-4-vs-adam0/acc/n}{3}
\pndef{e13d/cifar100-10t-cil/der/shared_reinit/adaml25e-4-vs-adam0/acc/p}{0.003}
\pndef{e13d/cifar100-10t-cil/der/shared_reinit/adaml25e-4-vs-adam0/acc/wins}{0/3}
\pndef{e13d/cifar100-10t-cil/der/shared_reinit/adaml25e-4-vs-adam0/cilunit/ci}{[$-$9.9, $-$3.0]}
\pndef{e13d/cifar100-10t-cil/der/shared_reinit/adaml25e-4-vs-adam0/cilunit/diff}{$-$6.4}
\pndef{e13d/cifar100-10t-cil/der/shared_reinit/adaml25e-4-vs-adam0/cilunit/hw}{3.4}
\pndef{e13d/cifar100-10t-cil/der/shared_reinit/adaml25e-4-vs-adam0/cilunit/n}{3}
\pndef{e13d/cifar100-10t-cil/der/shared_reinit/adaml25e-4-vs-adam0/cilunit/p}{0.015}
\pndef{e13d/cifar100-10t-cil/der/shared_reinit/adaml25e-4-vs-adam0/cilunit/wins}{0/3}
\pndef{e13d/cifar100-10t-cil/der/shared_reinit/adaml25e-4-vs-adam0/cilwa/ci}{[$-$3.9, $+$1.3]}
\pndef{e13d/cifar100-10t-cil/der/shared_reinit/adaml25e-4-vs-adam0/cilwa/diff}{$-$1.3}
\pndef{e13d/cifar100-10t-cil/der/shared_reinit/adaml25e-4-vs-adam0/cilwa/hw}{2.6}
\pndef{e13d/cifar100-10t-cil/der/shared_reinit/adaml25e-4-vs-adam0/cilwa/n}{3}
\pndef{e13d/cifar100-10t-cil/der/shared_reinit/adaml25e-4-vs-adam0/cilwa/p}{0.162}
\pndef{e13d/cifar100-10t-cil/der/shared_reinit/adaml25e-4-vs-adam0/cilwa/wins}{0/3}
\pndef{e13d/cifar100-10t-cil/der/shared_reinit/adaml25e-4-vs-adam0/probe/ci}{[$-$9.7, $-$1.8]}
\pndef{e13d/cifar100-10t-cil/der/shared_reinit/adaml25e-4-vs-adam0/probe/diff}{$-$5.7}
\pndef{e13d/cifar100-10t-cil/der/shared_reinit/adaml25e-4-vs-adam0/probe/hw}{4.0}
\pndef{e13d/cifar100-10t-cil/der/shared_reinit/adaml25e-4-vs-adam0/probe/n}{3}
\pndef{e13d/cifar100-10t-cil/der/shared_reinit/adaml25e-4-vs-adam0/probe/p}{0.025}
\pndef{e13d/cifar100-10t-cil/der/shared_reinit/adaml25e-4-vs-adam0/probe/wins}{0/3}
\pndef{e13d/cifar100-10t-cil/der/shared_reinit/adaml25e-4-vs-adaml21e-4/acc/ci}{[$-$1.4, $-$1.3]}
\pndef{e13d/cifar100-10t-cil/der/shared_reinit/adaml25e-4-vs-adaml21e-4/acc/diff}{$-$1.3}
\pndef{e13d/cifar100-10t-cil/der/shared_reinit/adaml25e-4-vs-adaml21e-4/acc/hw}{0.1}
\pndef{e13d/cifar100-10t-cil/der/shared_reinit/adaml25e-4-vs-adaml21e-4/acc/n}{3}
\pndef{e13d/cifar100-10t-cil/der/shared_reinit/adaml25e-4-vs-adaml21e-4/acc/p}{$<$0.001}
\pndef{e13d/cifar100-10t-cil/der/shared_reinit/adaml25e-4-vs-adaml21e-4/acc/wins}{0/3}
\pndef{e13d/cifar100-10t-cil/der/shared_reinit/adaml25e-4-vs-adaml21e-4/cilunit/ci}{[$-$7.0, 0.0]}
\pndef{e13d/cifar100-10t-cil/der/shared_reinit/adaml25e-4-vs-adaml21e-4/cilunit/diff}{$-$3.5}
\pndef{e13d/cifar100-10t-cil/der/shared_reinit/adaml25e-4-vs-adaml21e-4/cilunit/hw}{3.5}
\pndef{e13d/cifar100-10t-cil/der/shared_reinit/adaml25e-4-vs-adaml21e-4/cilunit/n}{3}
\pndef{e13d/cifar100-10t-cil/der/shared_reinit/adaml25e-4-vs-adaml21e-4/cilunit/p}{0.050}
\pndef{e13d/cifar100-10t-cil/der/shared_reinit/adaml25e-4-vs-adaml21e-4/cilunit/wins}{0/3}
\pndef{e13d/cifar100-10t-cil/der/shared_reinit/adaml25e-4-vs-adaml21e-4/cilwa/ci}{[$-$4.2, $+$1.9]}
\pndef{e13d/cifar100-10t-cil/der/shared_reinit/adaml25e-4-vs-adaml21e-4/cilwa/diff}{$-$1.2}
\pndef{e13d/cifar100-10t-cil/der/shared_reinit/adaml25e-4-vs-adaml21e-4/cilwa/hw}{3.0}
\pndef{e13d/cifar100-10t-cil/der/shared_reinit/adaml25e-4-vs-adaml21e-4/cilwa/n}{3}
\pndef{e13d/cifar100-10t-cil/der/shared_reinit/adaml25e-4-vs-adaml21e-4/cilwa/p}{0.240}
\pndef{e13d/cifar100-10t-cil/der/shared_reinit/adaml25e-4-vs-adaml21e-4/cilwa/wins}{1/3}
\pndef{e13d/cifar100-10t-cil/der/shared_reinit/adaml25e-4-vs-adaml21e-4/probe/ci}{[$-$7.8, $-$2.0]}
\pndef{e13d/cifar100-10t-cil/der/shared_reinit/adaml25e-4-vs-adaml21e-4/probe/diff}{$-$4.9}
\pndef{e13d/cifar100-10t-cil/der/shared_reinit/adaml25e-4-vs-adaml21e-4/probe/hw}{2.9}
\pndef{e13d/cifar100-10t-cil/der/shared_reinit/adaml25e-4-vs-adaml21e-4/probe/n}{3}
\pndef{e13d/cifar100-10t-cil/der/shared_reinit/adaml25e-4-vs-adaml21e-4/probe/p}{0.019}
\pndef{e13d/cifar100-10t-cil/der/shared_reinit/adaml25e-4-vs-adaml21e-4/probe/wins}{0/3}
\pndef{e13d/cifar100-10t-cil/der/shared_reinit/adaml25e-4-vs-adamw0.05/acc/ci}{[$-$1.2, $-$1.1]}
\pndef{e13d/cifar100-10t-cil/der/shared_reinit/adaml25e-4-vs-adamw0.05/acc/diff}{$-$1.2}
\pndef{e13d/cifar100-10t-cil/der/shared_reinit/adaml25e-4-vs-adamw0.05/acc/hw}{0.0}
\pndef{e13d/cifar100-10t-cil/der/shared_reinit/adaml25e-4-vs-adamw0.05/acc/n}{3}
\pndef{e13d/cifar100-10t-cil/der/shared_reinit/adaml25e-4-vs-adamw0.05/acc/p}{$<$0.001}
\pndef{e13d/cifar100-10t-cil/der/shared_reinit/adaml25e-4-vs-adamw0.05/acc/wins}{0/3}
\pndef{e13d/cifar100-10t-cil/der/shared_reinit/adaml25e-4-vs-adamw0.05/cilunit/ci}{[$-$10.3, $-$2.8]}
\pndef{e13d/cifar100-10t-cil/der/shared_reinit/adaml25e-4-vs-adamw0.05/cilunit/diff}{$-$6.6}
\pndef{e13d/cifar100-10t-cil/der/shared_reinit/adaml25e-4-vs-adamw0.05/cilunit/hw}{3.8}
\pndef{e13d/cifar100-10t-cil/der/shared_reinit/adaml25e-4-vs-adamw0.05/cilunit/n}{3}
\pndef{e13d/cifar100-10t-cil/der/shared_reinit/adaml25e-4-vs-adamw0.05/cilunit/p}{0.017}
\pndef{e13d/cifar100-10t-cil/der/shared_reinit/adaml25e-4-vs-adamw0.05/cilunit/wins}{0/3}
\pndef{e13d/cifar100-10t-cil/der/shared_reinit/adaml25e-4-vs-adamw0.05/cilwa/ci}{[$-$3.7, $+$0.9]}
\pndef{e13d/cifar100-10t-cil/der/shared_reinit/adaml25e-4-vs-adamw0.05/cilwa/diff}{$-$1.4}
\pndef{e13d/cifar100-10t-cil/der/shared_reinit/adaml25e-4-vs-adamw0.05/cilwa/hw}{2.3}
\pndef{e13d/cifar100-10t-cil/der/shared_reinit/adaml25e-4-vs-adamw0.05/cilwa/n}{3}
\pndef{e13d/cifar100-10t-cil/der/shared_reinit/adaml25e-4-vs-adamw0.05/cilwa/p}{0.119}
\pndef{e13d/cifar100-10t-cil/der/shared_reinit/adaml25e-4-vs-adamw0.05/cilwa/wins}{0/3}
\pndef{e13d/cifar100-10t-cil/der/shared_reinit/adaml25e-4-vs-adamw0.05/probe/ci}{[$-$8.1, $-$2.9]}
\pndef{e13d/cifar100-10t-cil/der/shared_reinit/adaml25e-4-vs-adamw0.05/probe/diff}{$-$5.5}
\pndef{e13d/cifar100-10t-cil/der/shared_reinit/adaml25e-4-vs-adamw0.05/probe/hw}{2.6}
\pndef{e13d/cifar100-10t-cil/der/shared_reinit/adaml25e-4-vs-adamw0.05/probe/n}{3}
\pndef{e13d/cifar100-10t-cil/der/shared_reinit/adaml25e-4-vs-adamw0.05/probe/p}{0.012}
\pndef{e13d/cifar100-10t-cil/der/shared_reinit/adaml25e-4-vs-adamw0.05/probe/wins}{0/3}
\pndef{e13d/cifar100-10t-cil/der/shared_reinit/adaml25e-4-vs-sgd1e-4/acc/ci}{[$-$1.2, $-$0.7]}
\pndef{e13d/cifar100-10t-cil/der/shared_reinit/adaml25e-4-vs-sgd1e-4/acc/diff}{$-$1.0}
\pndef{e13d/cifar100-10t-cil/der/shared_reinit/adaml25e-4-vs-sgd1e-4/acc/hw}{0.2}
\pndef{e13d/cifar100-10t-cil/der/shared_reinit/adaml25e-4-vs-sgd1e-4/acc/n}{3}
\pndef{e13d/cifar100-10t-cil/der/shared_reinit/adaml25e-4-vs-sgd1e-4/acc/p}{0.003}
\pndef{e13d/cifar100-10t-cil/der/shared_reinit/adaml25e-4-vs-sgd1e-4/acc/wins}{0/3}
\pndef{e13d/cifar100-10t-cil/der/shared_reinit/adaml25e-4-vs-sgd1e-4/cilunit/ci}{[$-$8.7, $-$6.1]}
\pndef{e13d/cifar100-10t-cil/der/shared_reinit/adaml25e-4-vs-sgd1e-4/cilunit/diff}{$-$7.4}
\pndef{e13d/cifar100-10t-cil/der/shared_reinit/adaml25e-4-vs-sgd1e-4/cilunit/hw}{1.3}
\pndef{e13d/cifar100-10t-cil/der/shared_reinit/adaml25e-4-vs-sgd1e-4/cilunit/n}{3}
\pndef{e13d/cifar100-10t-cil/der/shared_reinit/adaml25e-4-vs-sgd1e-4/cilunit/p}{0.002}
\pndef{e13d/cifar100-10t-cil/der/shared_reinit/adaml25e-4-vs-sgd1e-4/cilunit/wins}{0/3}
\pndef{e13d/cifar100-10t-cil/der/shared_reinit/adaml25e-4-vs-sgd1e-4/cilwa/ci}{[$-$3.8, $+$2.0]}
\pndef{e13d/cifar100-10t-cil/der/shared_reinit/adaml25e-4-vs-sgd1e-4/cilwa/diff}{$-$0.9}
\pndef{e13d/cifar100-10t-cil/der/shared_reinit/adaml25e-4-vs-sgd1e-4/cilwa/hw}{2.9}
\pndef{e13d/cifar100-10t-cil/der/shared_reinit/adaml25e-4-vs-sgd1e-4/cilwa/n}{3}
\pndef{e13d/cifar100-10t-cil/der/shared_reinit/adaml25e-4-vs-sgd1e-4/cilwa/p}{0.295}
\pndef{e13d/cifar100-10t-cil/der/shared_reinit/adaml25e-4-vs-sgd1e-4/cilwa/wins}{1/3}
\pndef{e13d/cifar100-10t-cil/der/shared_reinit/adaml25e-4-vs-sgd1e-4/probe/ci}{[$-$3.8, $+$4.7]}
\pndef{e13d/cifar100-10t-cil/der/shared_reinit/adaml25e-4-vs-sgd1e-4/probe/diff}{$+$0.4}
\pndef{e13d/cifar100-10t-cil/der/shared_reinit/adaml25e-4-vs-sgd1e-4/probe/hw}{4.3}
\pndef{e13d/cifar100-10t-cil/der/shared_reinit/adaml25e-4-vs-sgd1e-4/probe/n}{3}
\pndef{e13d/cifar100-10t-cil/der/shared_reinit/adaml25e-4-vs-sgd1e-4/probe/p}{0.716}
\pndef{e13d/cifar100-10t-cil/der/shared_reinit/adaml25e-4-vs-sgd1e-4/probe/wins}{2/3}
\pndef{e13d/cifar100-10t-cil/der/shared_reinit/adamw0.05-vs-adam0/acc/ci}{[$-$0.3, $+$0.2]}
\pndef{e13d/cifar100-10t-cil/der/shared_reinit/adamw0.05-vs-adam0/acc/diff}{0.0}
\pndef{e13d/cifar100-10t-cil/der/shared_reinit/adamw0.05-vs-adam0/acc/hw}{0.3}
\pndef{e13d/cifar100-10t-cil/der/shared_reinit/adamw0.05-vs-adam0/acc/n}{3}
\pndef{e13d/cifar100-10t-cil/der/shared_reinit/adamw0.05-vs-adam0/acc/p}{0.574}
\pndef{e13d/cifar100-10t-cil/der/shared_reinit/adamw0.05-vs-adam0/acc/wins}{1/3}
\pndef{e13d/cifar100-10t-cil/der/shared_reinit/adamw0.05-vs-adam0/cilunit/ci}{[$-$1.4, $+$1.6]}
\pndef{e13d/cifar100-10t-cil/der/shared_reinit/adamw0.05-vs-adam0/cilunit/diff}{$+$0.1}
\pndef{e13d/cifar100-10t-cil/der/shared_reinit/adamw0.05-vs-adam0/cilunit/hw}{1.5}
\pndef{e13d/cifar100-10t-cil/der/shared_reinit/adamw0.05-vs-adam0/cilunit/n}{3}
\pndef{e13d/cifar100-10t-cil/der/shared_reinit/adamw0.05-vs-adam0/cilunit/p}{0.761}
\pndef{e13d/cifar100-10t-cil/der/shared_reinit/adamw0.05-vs-adam0/cilunit/wins}{2/3}
\pndef{e13d/cifar100-10t-cil/der/shared_reinit/adamw0.05-vs-adam0/cilwa/ci}{[$-$0.2, $+$0.4]}
\pndef{e13d/cifar100-10t-cil/der/shared_reinit/adamw0.05-vs-adam0/cilwa/diff}{$+$0.1}
\pndef{e13d/cifar100-10t-cil/der/shared_reinit/adamw0.05-vs-adam0/cilwa/hw}{0.3}
\pndef{e13d/cifar100-10t-cil/der/shared_reinit/adamw0.05-vs-adam0/cilwa/n}{3}
\pndef{e13d/cifar100-10t-cil/der/shared_reinit/adamw0.05-vs-adam0/cilwa/p}{0.336}
\pndef{e13d/cifar100-10t-cil/der/shared_reinit/adamw0.05-vs-adam0/cilwa/wins}{2/3}
\pndef{e13d/cifar100-10t-cil/der/shared_reinit/adamw0.05-vs-adam0/probe/ci}{[$-$1.9, $+$1.5]}
\pndef{e13d/cifar100-10t-cil/der/shared_reinit/adamw0.05-vs-adam0/probe/diff}{$-$0.2}
\pndef{e13d/cifar100-10t-cil/der/shared_reinit/adamw0.05-vs-adam0/probe/hw}{1.7}
\pndef{e13d/cifar100-10t-cil/der/shared_reinit/adamw0.05-vs-adam0/probe/n}{3}
\pndef{e13d/cifar100-10t-cil/der/shared_reinit/adamw0.05-vs-adam0/probe/p}{0.656}
\pndef{e13d/cifar100-10t-cil/der/shared_reinit/adamw0.05-vs-adam0/probe/wins}{1/3}
\pndef{e13d/cifar100-10t-cil/der/shared_reinit/adamw0.05-vs-adaml21e-4/acc/ci}{[$-$0.2, $-$0.1]}
\pndef{e13d/cifar100-10t-cil/der/shared_reinit/adamw0.05-vs-adaml21e-4/acc/diff}{$-$0.2}
\pndef{e13d/cifar100-10t-cil/der/shared_reinit/adamw0.05-vs-adaml21e-4/acc/hw}{0.0}
\pndef{e13d/cifar100-10t-cil/der/shared_reinit/adamw0.05-vs-adaml21e-4/acc/n}{3}
\pndef{e13d/cifar100-10t-cil/der/shared_reinit/adamw0.05-vs-adaml21e-4/acc/p}{0.005}
\pndef{e13d/cifar100-10t-cil/der/shared_reinit/adamw0.05-vs-adaml21e-4/acc/wins}{0/3}
\pndef{e13d/cifar100-10t-cil/der/shared_reinit/adamw0.05-vs-adaml21e-4/cilunit/ci}{[$+$1.4, $+$4.7]}
\pndef{e13d/cifar100-10t-cil/der/shared_reinit/adamw0.05-vs-adaml21e-4/cilunit/diff}{$+$3.1}
\pndef{e13d/cifar100-10t-cil/der/shared_reinit/adamw0.05-vs-adaml21e-4/cilunit/hw}{1.6}
\pndef{e13d/cifar100-10t-cil/der/shared_reinit/adamw0.05-vs-adaml21e-4/cilunit/n}{3}
\pndef{e13d/cifar100-10t-cil/der/shared_reinit/adamw0.05-vs-adaml21e-4/cilunit/p}{0.015}
\pndef{e13d/cifar100-10t-cil/der/shared_reinit/adamw0.05-vs-adaml21e-4/cilunit/wins}{3/3}
\pndef{e13d/cifar100-10t-cil/der/shared_reinit/adamw0.05-vs-adaml21e-4/cilwa/ci}{[$-$0.6, $+$1.1]}
\pndef{e13d/cifar100-10t-cil/der/shared_reinit/adamw0.05-vs-adaml21e-4/cilwa/diff}{$+$0.3}
\pndef{e13d/cifar100-10t-cil/der/shared_reinit/adamw0.05-vs-adaml21e-4/cilwa/hw}{0.8}
\pndef{e13d/cifar100-10t-cil/der/shared_reinit/adamw0.05-vs-adaml21e-4/cilwa/n}{3}
\pndef{e13d/cifar100-10t-cil/der/shared_reinit/adamw0.05-vs-adaml21e-4/cilwa/p}{0.316}
\pndef{e13d/cifar100-10t-cil/der/shared_reinit/adamw0.05-vs-adaml21e-4/cilwa/wins}{2/3}
\pndef{e13d/cifar100-10t-cil/der/shared_reinit/adamw0.05-vs-adaml21e-4/probe/ci}{[$-$0.4, $+$1.7]}
\pndef{e13d/cifar100-10t-cil/der/shared_reinit/adamw0.05-vs-adaml21e-4/probe/diff}{$+$0.6}
\pndef{e13d/cifar100-10t-cil/der/shared_reinit/adamw0.05-vs-adaml21e-4/probe/hw}{1.0}
\pndef{e13d/cifar100-10t-cil/der/shared_reinit/adamw0.05-vs-adaml21e-4/probe/n}{3}
\pndef{e13d/cifar100-10t-cil/der/shared_reinit/adamw0.05-vs-adaml21e-4/probe/p}{0.130}
\pndef{e13d/cifar100-10t-cil/der/shared_reinit/adamw0.05-vs-adaml21e-4/probe/wins}{3/3}
\pndef{e13d/cifar100-10t-cil/der/shared_reinit/adamw0.05-vs-adaml25e-4/acc/ci}{[$+$1.1, $+$1.2]}
\pndef{e13d/cifar100-10t-cil/der/shared_reinit/adamw0.05-vs-adaml25e-4/acc/diff}{$+$1.2}
\pndef{e13d/cifar100-10t-cil/der/shared_reinit/adamw0.05-vs-adaml25e-4/acc/hw}{0.0}
\pndef{e13d/cifar100-10t-cil/der/shared_reinit/adamw0.05-vs-adaml25e-4/acc/n}{3}
\pndef{e13d/cifar100-10t-cil/der/shared_reinit/adamw0.05-vs-adaml25e-4/acc/p}{$<$0.001}
\pndef{e13d/cifar100-10t-cil/der/shared_reinit/adamw0.05-vs-adaml25e-4/acc/wins}{3/3}
\pndef{e13d/cifar100-10t-cil/der/shared_reinit/adamw0.05-vs-adaml25e-4/cilunit/ci}{[$+$2.8, $+$10.3]}
\pndef{e13d/cifar100-10t-cil/der/shared_reinit/adamw0.05-vs-adaml25e-4/cilunit/diff}{$+$6.6}
\pndef{e13d/cifar100-10t-cil/der/shared_reinit/adamw0.05-vs-adaml25e-4/cilunit/hw}{3.8}
\pndef{e13d/cifar100-10t-cil/der/shared_reinit/adamw0.05-vs-adaml25e-4/cilunit/n}{3}
\pndef{e13d/cifar100-10t-cil/der/shared_reinit/adamw0.05-vs-adaml25e-4/cilunit/p}{0.017}
\pndef{e13d/cifar100-10t-cil/der/shared_reinit/adamw0.05-vs-adaml25e-4/cilunit/wins}{3/3}
\pndef{e13d/cifar100-10t-cil/der/shared_reinit/adamw0.05-vs-adaml25e-4/cilwa/ci}{[$-$0.9, $+$3.7]}
\pndef{e13d/cifar100-10t-cil/der/shared_reinit/adamw0.05-vs-adaml25e-4/cilwa/diff}{$+$1.4}
\pndef{e13d/cifar100-10t-cil/der/shared_reinit/adamw0.05-vs-adaml25e-4/cilwa/hw}{2.3}
\pndef{e13d/cifar100-10t-cil/der/shared_reinit/adamw0.05-vs-adaml25e-4/cilwa/n}{3}
\pndef{e13d/cifar100-10t-cil/der/shared_reinit/adamw0.05-vs-adaml25e-4/cilwa/p}{0.119}
\pndef{e13d/cifar100-10t-cil/der/shared_reinit/adamw0.05-vs-adaml25e-4/cilwa/wins}{3/3}
\pndef{e13d/cifar100-10t-cil/der/shared_reinit/adamw0.05-vs-adaml25e-4/probe/ci}{[$+$2.9, $+$8.1]}
\pndef{e13d/cifar100-10t-cil/der/shared_reinit/adamw0.05-vs-adaml25e-4/probe/diff}{$+$5.5}
\pndef{e13d/cifar100-10t-cil/der/shared_reinit/adamw0.05-vs-adaml25e-4/probe/hw}{2.6}
\pndef{e13d/cifar100-10t-cil/der/shared_reinit/adamw0.05-vs-adaml25e-4/probe/n}{3}
\pndef{e13d/cifar100-10t-cil/der/shared_reinit/adamw0.05-vs-adaml25e-4/probe/p}{0.012}
\pndef{e13d/cifar100-10t-cil/der/shared_reinit/adamw0.05-vs-adaml25e-4/probe/wins}{3/3}
\pndef{e13d/cifar100-10t-cil/der/shared_reinit/adamw0.05-vs-sgd1e-4/acc/ci}{[0.0, $+$0.5]}
\pndef{e13d/cifar100-10t-cil/der/shared_reinit/adamw0.05-vs-sgd1e-4/acc/diff}{$+$0.2}
\pndef{e13d/cifar100-10t-cil/der/shared_reinit/adamw0.05-vs-sgd1e-4/acc/hw}{0.2}
\pndef{e13d/cifar100-10t-cil/der/shared_reinit/adamw0.05-vs-sgd1e-4/acc/n}{3}
\pndef{e13d/cifar100-10t-cil/der/shared_reinit/adamw0.05-vs-sgd1e-4/acc/p}{0.068}
\pndef{e13d/cifar100-10t-cil/der/shared_reinit/adamw0.05-vs-sgd1e-4/acc/wins}{3/3}
\pndef{e13d/cifar100-10t-cil/der/shared_reinit/adamw0.05-vs-sgd1e-4/cilunit/ci}{[$-$3.4, $+$1.7]}
\pndef{e13d/cifar100-10t-cil/der/shared_reinit/adamw0.05-vs-sgd1e-4/cilunit/diff}{$-$0.8}
\pndef{e13d/cifar100-10t-cil/der/shared_reinit/adamw0.05-vs-sgd1e-4/cilunit/hw}{2.6}
\pndef{e13d/cifar100-10t-cil/der/shared_reinit/adamw0.05-vs-sgd1e-4/cilunit/n}{3}
\pndef{e13d/cifar100-10t-cil/der/shared_reinit/adamw0.05-vs-sgd1e-4/cilunit/p}{0.294}
\pndef{e13d/cifar100-10t-cil/der/shared_reinit/adamw0.05-vs-sgd1e-4/cilunit/wins}{0/3}
\pndef{e13d/cifar100-10t-cil/der/shared_reinit/adamw0.05-vs-sgd1e-4/cilwa/ci}{[$-$0.3, $+$1.2]}
\pndef{e13d/cifar100-10t-cil/der/shared_reinit/adamw0.05-vs-sgd1e-4/cilwa/diff}{$+$0.5}
\pndef{e13d/cifar100-10t-cil/der/shared_reinit/adamw0.05-vs-sgd1e-4/cilwa/hw}{0.7}
\pndef{e13d/cifar100-10t-cil/der/shared_reinit/adamw0.05-vs-sgd1e-4/cilwa/n}{3}
\pndef{e13d/cifar100-10t-cil/der/shared_reinit/adamw0.05-vs-sgd1e-4/cilwa/p}{0.108}
\pndef{e13d/cifar100-10t-cil/der/shared_reinit/adamw0.05-vs-sgd1e-4/cilwa/wins}{3/3}
\pndef{e13d/cifar100-10t-cil/der/shared_reinit/adamw0.05-vs-sgd1e-4/probe/ci}{[$+$3.6, $+$8.2]}
\pndef{e13d/cifar100-10t-cil/der/shared_reinit/adamw0.05-vs-sgd1e-4/probe/diff}{$+$5.9}
\pndef{e13d/cifar100-10t-cil/der/shared_reinit/adamw0.05-vs-sgd1e-4/probe/hw}{2.3}
\pndef{e13d/cifar100-10t-cil/der/shared_reinit/adamw0.05-vs-sgd1e-4/probe/n}{3}
\pndef{e13d/cifar100-10t-cil/der/shared_reinit/adamw0.05-vs-sgd1e-4/probe/p}{0.008}
\pndef{e13d/cifar100-10t-cil/der/shared_reinit/adamw0.05-vs-sgd1e-4/probe/wins}{3/3}
\pndef{e13d/cifar100-10t-cil/er/shared/adaml21e-4-vs-adam0/acc/ci}{[$-$10.0, $-$7.3]}
\pndef{e13d/cifar100-10t-cil/er/shared/adaml21e-4-vs-adam0/acc/diff}{$-$8.6}
\pndef{e13d/cifar100-10t-cil/er/shared/adaml21e-4-vs-adam0/acc/hw}{1.4}
\pndef{e13d/cifar100-10t-cil/er/shared/adaml21e-4-vs-adam0/acc/n}{10}
\pndef{e13d/cifar100-10t-cil/er/shared/adaml21e-4-vs-adam0/acc/p}{$<$0.001}
\pndef{e13d/cifar100-10t-cil/er/shared/adaml21e-4-vs-adam0/acc/wins}{0/10}
\pndef{e13d/cifar100-10t-cil/er/shared/adaml21e-4-vs-adam0/cilunit/ci}{[$-$10.3, $-$7.3]}
\pndef{e13d/cifar100-10t-cil/er/shared/adaml21e-4-vs-adam0/cilunit/diff}{$-$8.8}
\pndef{e13d/cifar100-10t-cil/er/shared/adaml21e-4-vs-adam0/cilunit/hw}{1.5}
\pndef{e13d/cifar100-10t-cil/er/shared/adaml21e-4-vs-adam0/cilunit/n}{10}
\pndef{e13d/cifar100-10t-cil/er/shared/adaml21e-4-vs-adam0/cilunit/p}{$<$0.001}
\pndef{e13d/cifar100-10t-cil/er/shared/adaml21e-4-vs-adam0/cilunit/wins}{0/10}
\pndef{e13d/cifar100-10t-cil/er/shared/adaml21e-4-vs-adam0/cilwa/ci}{[$-$9.9, $-$7.1]}
\pndef{e13d/cifar100-10t-cil/er/shared/adaml21e-4-vs-adam0/cilwa/diff}{$-$8.5}
\pndef{e13d/cifar100-10t-cil/er/shared/adaml21e-4-vs-adam0/cilwa/hw}{1.4}
\pndef{e13d/cifar100-10t-cil/er/shared/adaml21e-4-vs-adam0/cilwa/n}{10}
\pndef{e13d/cifar100-10t-cil/er/shared/adaml21e-4-vs-adam0/cilwa/p}{$<$0.001}
\pndef{e13d/cifar100-10t-cil/er/shared/adaml21e-4-vs-adam0/cilwa/wins}{0/10}
\pndef{e13d/cifar100-10t-cil/er/shared/adaml21e-4-vs-adam0/probe/ci}{[$-$2.6, $-$1.7]}
\pndef{e13d/cifar100-10t-cil/er/shared/adaml21e-4-vs-adam0/probe/diff}{$-$2.1}
\pndef{e13d/cifar100-10t-cil/er/shared/adaml21e-4-vs-adam0/probe/hw}{0.4}
\pndef{e13d/cifar100-10t-cil/er/shared/adaml21e-4-vs-adam0/probe/n}{10}
\pndef{e13d/cifar100-10t-cil/er/shared/adaml21e-4-vs-adam0/probe/p}{$<$0.001}
\pndef{e13d/cifar100-10t-cil/er/shared/adaml21e-4-vs-adam0/probe/wins}{0/10}
\pndef{e13d/cifar100-10t-cil/er/shared/adaml21e-4-vs-adaml25e-4/acc/ci}{[$+$11.2, $+$13.3]}
\pndef{e13d/cifar100-10t-cil/er/shared/adaml21e-4-vs-adaml25e-4/acc/diff}{$+$12.3}
\pndef{e13d/cifar100-10t-cil/er/shared/adaml21e-4-vs-adaml25e-4/acc/hw}{1.0}
\pndef{e13d/cifar100-10t-cil/er/shared/adaml21e-4-vs-adaml25e-4/acc/n}{10}
\pndef{e13d/cifar100-10t-cil/er/shared/adaml21e-4-vs-adaml25e-4/acc/p}{$<$0.001}
\pndef{e13d/cifar100-10t-cil/er/shared/adaml21e-4-vs-adaml25e-4/acc/wins}{10/10}
\pndef{e13d/cifar100-10t-cil/er/shared/adaml21e-4-vs-adaml25e-4/cilunit/ci}{[$+$8.8, $+$11.3]}
\pndef{e13d/cifar100-10t-cil/er/shared/adaml21e-4-vs-adaml25e-4/cilunit/diff}{$+$10.0}
\pndef{e13d/cifar100-10t-cil/er/shared/adaml21e-4-vs-adaml25e-4/cilunit/hw}{1.2}
\pndef{e13d/cifar100-10t-cil/er/shared/adaml21e-4-vs-adaml25e-4/cilunit/n}{10}
\pndef{e13d/cifar100-10t-cil/er/shared/adaml21e-4-vs-adaml25e-4/cilunit/p}{$<$0.001}
\pndef{e13d/cifar100-10t-cil/er/shared/adaml21e-4-vs-adaml25e-4/cilunit/wins}{10/10}
\pndef{e13d/cifar100-10t-cil/er/shared/adaml21e-4-vs-adaml25e-4/cilwa/ci}{[$+$9.1, $+$11.2]}
\pndef{e13d/cifar100-10t-cil/er/shared/adaml21e-4-vs-adaml25e-4/cilwa/diff}{$+$10.2}
\pndef{e13d/cifar100-10t-cil/er/shared/adaml21e-4-vs-adaml25e-4/cilwa/hw}{1.1}
\pndef{e13d/cifar100-10t-cil/er/shared/adaml21e-4-vs-adaml25e-4/cilwa/n}{10}
\pndef{e13d/cifar100-10t-cil/er/shared/adaml21e-4-vs-adaml25e-4/cilwa/p}{$<$0.001}
\pndef{e13d/cifar100-10t-cil/er/shared/adaml21e-4-vs-adaml25e-4/cilwa/wins}{10/10}
\pndef{e13d/cifar100-10t-cil/er/shared/adaml21e-4-vs-adaml25e-4/probe/ci}{[$+$4.2, $+$5.8]}
\pndef{e13d/cifar100-10t-cil/er/shared/adaml21e-4-vs-adaml25e-4/probe/diff}{$+$5.0}
\pndef{e13d/cifar100-10t-cil/er/shared/adaml21e-4-vs-adaml25e-4/probe/hw}{0.8}
\pndef{e13d/cifar100-10t-cil/er/shared/adaml21e-4-vs-adaml25e-4/probe/n}{10}
\pndef{e13d/cifar100-10t-cil/er/shared/adaml21e-4-vs-adaml25e-4/probe/p}{$<$0.001}
\pndef{e13d/cifar100-10t-cil/er/shared/adaml21e-4-vs-adaml25e-4/probe/wins}{10/10}
\pndef{e13d/cifar100-10t-cil/er/shared/adaml21e-4-vs-adamw0.05/acc/ci}{[$-$9.6, $-$6.5]}
\pndef{e13d/cifar100-10t-cil/er/shared/adaml21e-4-vs-adamw0.05/acc/diff}{$-$8.0}
\pndef{e13d/cifar100-10t-cil/er/shared/adaml21e-4-vs-adamw0.05/acc/hw}{1.5}
\pndef{e13d/cifar100-10t-cil/er/shared/adaml21e-4-vs-adamw0.05/acc/n}{10}
\pndef{e13d/cifar100-10t-cil/er/shared/adaml21e-4-vs-adamw0.05/acc/p}{$<$0.001}
\pndef{e13d/cifar100-10t-cil/er/shared/adaml21e-4-vs-adamw0.05/acc/wins}{0/10}
\pndef{e13d/cifar100-10t-cil/er/shared/adaml21e-4-vs-adamw0.05/cilunit/ci}{[$-$9.9, $-$6.5]}
\pndef{e13d/cifar100-10t-cil/er/shared/adaml21e-4-vs-adamw0.05/cilunit/diff}{$-$8.2}
\pndef{e13d/cifar100-10t-cil/er/shared/adaml21e-4-vs-adamw0.05/cilunit/hw}{1.7}
\pndef{e13d/cifar100-10t-cil/er/shared/adaml21e-4-vs-adamw0.05/cilunit/n}{10}
\pndef{e13d/cifar100-10t-cil/er/shared/adaml21e-4-vs-adamw0.05/cilunit/p}{$<$0.001}
\pndef{e13d/cifar100-10t-cil/er/shared/adaml21e-4-vs-adamw0.05/cilunit/wins}{0/10}
\pndef{e13d/cifar100-10t-cil/er/shared/adaml21e-4-vs-adamw0.05/cilwa/ci}{[$-$9.2, $-$6.3]}
\pndef{e13d/cifar100-10t-cil/er/shared/adaml21e-4-vs-adamw0.05/cilwa/diff}{$-$7.8}
\pndef{e13d/cifar100-10t-cil/er/shared/adaml21e-4-vs-adamw0.05/cilwa/hw}{1.4}
\pndef{e13d/cifar100-10t-cil/er/shared/adaml21e-4-vs-adamw0.05/cilwa/n}{10}
\pndef{e13d/cifar100-10t-cil/er/shared/adaml21e-4-vs-adamw0.05/cilwa/p}{$<$0.001}
\pndef{e13d/cifar100-10t-cil/er/shared/adaml21e-4-vs-adamw0.05/cilwa/wins}{0/10}
\pndef{e13d/cifar100-10t-cil/er/shared/adaml21e-4-vs-adamw0.05/probe/ci}{[$-$2.6, $-$1.7]}
\pndef{e13d/cifar100-10t-cil/er/shared/adaml21e-4-vs-adamw0.05/probe/diff}{$-$2.1}
\pndef{e13d/cifar100-10t-cil/er/shared/adaml21e-4-vs-adamw0.05/probe/hw}{0.4}
\pndef{e13d/cifar100-10t-cil/er/shared/adaml21e-4-vs-adamw0.05/probe/n}{10}
\pndef{e13d/cifar100-10t-cil/er/shared/adaml21e-4-vs-adamw0.05/probe/p}{$<$0.001}
\pndef{e13d/cifar100-10t-cil/er/shared/adaml21e-4-vs-adamw0.05/probe/wins}{0/10}
\pndef{e13d/cifar100-10t-cil/er/shared/adaml21e-4-vs-sgd1e-4/acc/ci}{[$-$5.3, $-$2.9]}
\pndef{e13d/cifar100-10t-cil/er/shared/adaml21e-4-vs-sgd1e-4/acc/diff}{$-$4.1}
\pndef{e13d/cifar100-10t-cil/er/shared/adaml21e-4-vs-sgd1e-4/acc/hw}{1.2}
\pndef{e13d/cifar100-10t-cil/er/shared/adaml21e-4-vs-sgd1e-4/acc/n}{10}
\pndef{e13d/cifar100-10t-cil/er/shared/adaml21e-4-vs-sgd1e-4/acc/p}{$<$0.001}
\pndef{e13d/cifar100-10t-cil/er/shared/adaml21e-4-vs-sgd1e-4/acc/wins}{0/10}
\pndef{e13d/cifar100-10t-cil/er/shared/adaml21e-4-vs-sgd1e-4/cilunit/ci}{[$-$2.1, $-$0.6]}
\pndef{e13d/cifar100-10t-cil/er/shared/adaml21e-4-vs-sgd1e-4/cilunit/diff}{$-$1.4}
\pndef{e13d/cifar100-10t-cil/er/shared/adaml21e-4-vs-sgd1e-4/cilunit/hw}{0.8}
\pndef{e13d/cifar100-10t-cil/er/shared/adaml21e-4-vs-sgd1e-4/cilunit/n}{10}
\pndef{e13d/cifar100-10t-cil/er/shared/adaml21e-4-vs-sgd1e-4/cilunit/p}{0.003}
\pndef{e13d/cifar100-10t-cil/er/shared/adaml21e-4-vs-sgd1e-4/cilunit/wins}{1/10}
\pndef{e13d/cifar100-10t-cil/er/shared/adaml21e-4-vs-sgd1e-4/cilwa/ci}{[$-$3.0, $-$1.0]}
\pndef{e13d/cifar100-10t-cil/er/shared/adaml21e-4-vs-sgd1e-4/cilwa/diff}{$-$2.0}
\pndef{e13d/cifar100-10t-cil/er/shared/adaml21e-4-vs-sgd1e-4/cilwa/hw}{1.0}
\pndef{e13d/cifar100-10t-cil/er/shared/adaml21e-4-vs-sgd1e-4/cilwa/n}{10}
\pndef{e13d/cifar100-10t-cil/er/shared/adaml21e-4-vs-sgd1e-4/cilwa/p}{0.001}
\pndef{e13d/cifar100-10t-cil/er/shared/adaml21e-4-vs-sgd1e-4/cilwa/wins}{0/10}
\pndef{e13d/cifar100-10t-cil/er/shared/adaml21e-4-vs-sgd1e-4/probe/ci}{[$+$1.1, $+$2.8]}
\pndef{e13d/cifar100-10t-cil/er/shared/adaml21e-4-vs-sgd1e-4/probe/diff}{$+$2.0}
\pndef{e13d/cifar100-10t-cil/er/shared/adaml21e-4-vs-sgd1e-4/probe/hw}{0.8}
\pndef{e13d/cifar100-10t-cil/er/shared/adaml21e-4-vs-sgd1e-4/probe/n}{10}
\pndef{e13d/cifar100-10t-cil/er/shared/adaml21e-4-vs-sgd1e-4/probe/p}{$<$0.001}
\pndef{e13d/cifar100-10t-cil/er/shared/adaml21e-4-vs-sgd1e-4/probe/wins}{9/10}
\pndef{e13d/cifar100-10t-cil/er/shared/adaml25e-4-vs-adam0/acc/ci}{[$-$22.4, $-$19.5]}
\pndef{e13d/cifar100-10t-cil/er/shared/adaml25e-4-vs-adam0/acc/diff}{$-$20.9}
\pndef{e13d/cifar100-10t-cil/er/shared/adaml25e-4-vs-adam0/acc/hw}{1.5}
\pndef{e13d/cifar100-10t-cil/er/shared/adaml25e-4-vs-adam0/acc/n}{10}
\pndef{e13d/cifar100-10t-cil/er/shared/adaml25e-4-vs-adam0/acc/p}{$<$0.001}
\pndef{e13d/cifar100-10t-cil/er/shared/adaml25e-4-vs-adam0/acc/wins}{0/10}
\pndef{e13d/cifar100-10t-cil/er/shared/adaml25e-4-vs-adam0/cilunit/ci}{[$-$20.1, $-$17.6]}
\pndef{e13d/cifar100-10t-cil/er/shared/adaml25e-4-vs-adam0/cilunit/diff}{$-$18.9}
\pndef{e13d/cifar100-10t-cil/er/shared/adaml25e-4-vs-adam0/cilunit/hw}{1.3}
\pndef{e13d/cifar100-10t-cil/er/shared/adaml25e-4-vs-adam0/cilunit/n}{10}
\pndef{e13d/cifar100-10t-cil/er/shared/adaml25e-4-vs-adam0/cilunit/p}{$<$0.001}
\pndef{e13d/cifar100-10t-cil/er/shared/adaml25e-4-vs-adam0/cilunit/wins}{0/10}
\pndef{e13d/cifar100-10t-cil/er/shared/adaml25e-4-vs-adam0/cilwa/ci}{[$-$20.1, $-$17.3]}
\pndef{e13d/cifar100-10t-cil/er/shared/adaml25e-4-vs-adam0/cilwa/diff}{$-$18.7}
\pndef{e13d/cifar100-10t-cil/er/shared/adaml25e-4-vs-adam0/cilwa/hw}{1.4}
\pndef{e13d/cifar100-10t-cil/er/shared/adaml25e-4-vs-adam0/cilwa/n}{10}
\pndef{e13d/cifar100-10t-cil/er/shared/adaml25e-4-vs-adam0/cilwa/p}{$<$0.001}
\pndef{e13d/cifar100-10t-cil/er/shared/adaml25e-4-vs-adam0/cilwa/wins}{0/10}
\pndef{e13d/cifar100-10t-cil/er/shared/adaml25e-4-vs-adam0/probe/ci}{[$-$7.8, $-$6.4]}
\pndef{e13d/cifar100-10t-cil/er/shared/adaml25e-4-vs-adam0/probe/diff}{$-$7.1}
\pndef{e13d/cifar100-10t-cil/er/shared/adaml25e-4-vs-adam0/probe/hw}{0.7}
\pndef{e13d/cifar100-10t-cil/er/shared/adaml25e-4-vs-adam0/probe/n}{10}
\pndef{e13d/cifar100-10t-cil/er/shared/adaml25e-4-vs-adam0/probe/p}{$<$0.001}
\pndef{e13d/cifar100-10t-cil/er/shared/adaml25e-4-vs-adam0/probe/wins}{0/10}
\pndef{e13d/cifar100-10t-cil/er/shared/adaml25e-4-vs-adaml21e-4/acc/ci}{[$-$13.3, $-$11.2]}
\pndef{e13d/cifar100-10t-cil/er/shared/adaml25e-4-vs-adaml21e-4/acc/diff}{$-$12.3}
\pndef{e13d/cifar100-10t-cil/er/shared/adaml25e-4-vs-adaml21e-4/acc/hw}{1.0}
\pndef{e13d/cifar100-10t-cil/er/shared/adaml25e-4-vs-adaml21e-4/acc/n}{10}
\pndef{e13d/cifar100-10t-cil/er/shared/adaml25e-4-vs-adaml21e-4/acc/p}{$<$0.001}
\pndef{e13d/cifar100-10t-cil/er/shared/adaml25e-4-vs-adaml21e-4/acc/wins}{0/10}
\pndef{e13d/cifar100-10t-cil/er/shared/adaml25e-4-vs-adaml21e-4/cilunit/ci}{[$-$11.3, $-$8.8]}
\pndef{e13d/cifar100-10t-cil/er/shared/adaml25e-4-vs-adaml21e-4/cilunit/diff}{$-$10.0}
\pndef{e13d/cifar100-10t-cil/er/shared/adaml25e-4-vs-adaml21e-4/cilunit/hw}{1.2}
\pndef{e13d/cifar100-10t-cil/er/shared/adaml25e-4-vs-adaml21e-4/cilunit/n}{10}
\pndef{e13d/cifar100-10t-cil/er/shared/adaml25e-4-vs-adaml21e-4/cilunit/p}{$<$0.001}
\pndef{e13d/cifar100-10t-cil/er/shared/adaml25e-4-vs-adaml21e-4/cilunit/wins}{0/10}
\pndef{e13d/cifar100-10t-cil/er/shared/adaml25e-4-vs-adaml21e-4/cilwa/ci}{[$-$11.2, $-$9.1]}
\pndef{e13d/cifar100-10t-cil/er/shared/adaml25e-4-vs-adaml21e-4/cilwa/diff}{$-$10.2}
\pndef{e13d/cifar100-10t-cil/er/shared/adaml25e-4-vs-adaml21e-4/cilwa/hw}{1.1}
\pndef{e13d/cifar100-10t-cil/er/shared/adaml25e-4-vs-adaml21e-4/cilwa/n}{10}
\pndef{e13d/cifar100-10t-cil/er/shared/adaml25e-4-vs-adaml21e-4/cilwa/p}{$<$0.001}
\pndef{e13d/cifar100-10t-cil/er/shared/adaml25e-4-vs-adaml21e-4/cilwa/wins}{0/10}
\pndef{e13d/cifar100-10t-cil/er/shared/adaml25e-4-vs-adaml21e-4/probe/ci}{[$-$5.8, $-$4.2]}
\pndef{e13d/cifar100-10t-cil/er/shared/adaml25e-4-vs-adaml21e-4/probe/diff}{$-$5.0}
\pndef{e13d/cifar100-10t-cil/er/shared/adaml25e-4-vs-adaml21e-4/probe/hw}{0.8}
\pndef{e13d/cifar100-10t-cil/er/shared/adaml25e-4-vs-adaml21e-4/probe/n}{10}
\pndef{e13d/cifar100-10t-cil/er/shared/adaml25e-4-vs-adaml21e-4/probe/p}{$<$0.001}
\pndef{e13d/cifar100-10t-cil/er/shared/adaml25e-4-vs-adaml21e-4/probe/wins}{0/10}
\pndef{e13d/cifar100-10t-cil/er/shared/adaml25e-4-vs-adamw0.05/acc/ci}{[$-$21.9, $-$18.7]}
\pndef{e13d/cifar100-10t-cil/er/shared/adaml25e-4-vs-adamw0.05/acc/diff}{$-$20.3}
\pndef{e13d/cifar100-10t-cil/er/shared/adaml25e-4-vs-adamw0.05/acc/hw}{1.6}
\pndef{e13d/cifar100-10t-cil/er/shared/adaml25e-4-vs-adamw0.05/acc/n}{10}
\pndef{e13d/cifar100-10t-cil/er/shared/adaml25e-4-vs-adamw0.05/acc/p}{$<$0.001}
\pndef{e13d/cifar100-10t-cil/er/shared/adaml25e-4-vs-adamw0.05/acc/wins}{0/10}
\pndef{e13d/cifar100-10t-cil/er/shared/adaml25e-4-vs-adamw0.05/cilunit/ci}{[$-$19.7, $-$16.7]}
\pndef{e13d/cifar100-10t-cil/er/shared/adaml25e-4-vs-adamw0.05/cilunit/diff}{$-$18.2}
\pndef{e13d/cifar100-10t-cil/er/shared/adaml25e-4-vs-adamw0.05/cilunit/hw}{1.5}
\pndef{e13d/cifar100-10t-cil/er/shared/adaml25e-4-vs-adamw0.05/cilunit/n}{10}
\pndef{e13d/cifar100-10t-cil/er/shared/adaml25e-4-vs-adamw0.05/cilunit/p}{$<$0.001}
\pndef{e13d/cifar100-10t-cil/er/shared/adaml25e-4-vs-adamw0.05/cilunit/wins}{0/10}
\pndef{e13d/cifar100-10t-cil/er/shared/adaml25e-4-vs-adamw0.05/cilwa/ci}{[$-$19.5, $-$16.4]}
\pndef{e13d/cifar100-10t-cil/er/shared/adaml25e-4-vs-adamw0.05/cilwa/diff}{$-$17.9}
\pndef{e13d/cifar100-10t-cil/er/shared/adaml25e-4-vs-adamw0.05/cilwa/hw}{1.5}
\pndef{e13d/cifar100-10t-cil/er/shared/adaml25e-4-vs-adamw0.05/cilwa/n}{10}
\pndef{e13d/cifar100-10t-cil/er/shared/adaml25e-4-vs-adamw0.05/cilwa/p}{$<$0.001}
\pndef{e13d/cifar100-10t-cil/er/shared/adaml25e-4-vs-adamw0.05/cilwa/wins}{0/10}
\pndef{e13d/cifar100-10t-cil/er/shared/adaml25e-4-vs-adamw0.05/probe/ci}{[$-$7.9, $-$6.4]}
\pndef{e13d/cifar100-10t-cil/er/shared/adaml25e-4-vs-adamw0.05/probe/diff}{$-$7.1}
\pndef{e13d/cifar100-10t-cil/er/shared/adaml25e-4-vs-adamw0.05/probe/hw}{0.8}
\pndef{e13d/cifar100-10t-cil/er/shared/adaml25e-4-vs-adamw0.05/probe/n}{10}
\pndef{e13d/cifar100-10t-cil/er/shared/adaml25e-4-vs-adamw0.05/probe/p}{$<$0.001}
\pndef{e13d/cifar100-10t-cil/er/shared/adaml25e-4-vs-adamw0.05/probe/wins}{0/10}
\pndef{e13d/cifar100-10t-cil/er/shared/adaml25e-4-vs-sgd1e-4/acc/ci}{[$-$17.6, $-$15.2]}
\pndef{e13d/cifar100-10t-cil/er/shared/adaml25e-4-vs-sgd1e-4/acc/diff}{$-$16.4}
\pndef{e13d/cifar100-10t-cil/er/shared/adaml25e-4-vs-sgd1e-4/acc/hw}{1.2}
\pndef{e13d/cifar100-10t-cil/er/shared/adaml25e-4-vs-sgd1e-4/acc/n}{10}
\pndef{e13d/cifar100-10t-cil/er/shared/adaml25e-4-vs-sgd1e-4/acc/p}{$<$0.001}
\pndef{e13d/cifar100-10t-cil/er/shared/adaml25e-4-vs-sgd1e-4/acc/wins}{0/10}
\pndef{e13d/cifar100-10t-cil/er/shared/adaml25e-4-vs-sgd1e-4/cilunit/ci}{[$-$12.2, $-$10.6]}
\pndef{e13d/cifar100-10t-cil/er/shared/adaml25e-4-vs-sgd1e-4/cilunit/diff}{$-$11.4}
\pndef{e13d/cifar100-10t-cil/er/shared/adaml25e-4-vs-sgd1e-4/cilunit/hw}{0.8}
\pndef{e13d/cifar100-10t-cil/er/shared/adaml25e-4-vs-sgd1e-4/cilunit/n}{10}
\pndef{e13d/cifar100-10t-cil/er/shared/adaml25e-4-vs-sgd1e-4/cilunit/p}{$<$0.001}
\pndef{e13d/cifar100-10t-cil/er/shared/adaml25e-4-vs-sgd1e-4/cilunit/wins}{0/10}
\pndef{e13d/cifar100-10t-cil/er/shared/adaml25e-4-vs-sgd1e-4/cilwa/ci}{[$-$13.3, $-$11.0]}
\pndef{e13d/cifar100-10t-cil/er/shared/adaml25e-4-vs-sgd1e-4/cilwa/diff}{$-$12.2}
\pndef{e13d/cifar100-10t-cil/er/shared/adaml25e-4-vs-sgd1e-4/cilwa/hw}{1.2}
\pndef{e13d/cifar100-10t-cil/er/shared/adaml25e-4-vs-sgd1e-4/cilwa/n}{10}
\pndef{e13d/cifar100-10t-cil/er/shared/adaml25e-4-vs-sgd1e-4/cilwa/p}{$<$0.001}
\pndef{e13d/cifar100-10t-cil/er/shared/adaml25e-4-vs-sgd1e-4/cilwa/wins}{0/10}
\pndef{e13d/cifar100-10t-cil/er/shared/adaml25e-4-vs-sgd1e-4/probe/ci}{[$-$4.0, $-$2.1]}
\pndef{e13d/cifar100-10t-cil/er/shared/adaml25e-4-vs-sgd1e-4/probe/diff}{$-$3.0}
\pndef{e13d/cifar100-10t-cil/er/shared/adaml25e-4-vs-sgd1e-4/probe/hw}{1.0}
\pndef{e13d/cifar100-10t-cil/er/shared/adaml25e-4-vs-sgd1e-4/probe/n}{10}
\pndef{e13d/cifar100-10t-cil/er/shared/adaml25e-4-vs-sgd1e-4/probe/p}{$<$0.001}
\pndef{e13d/cifar100-10t-cil/er/shared/adaml25e-4-vs-sgd1e-4/probe/wins}{0/10}
\pndef{e13d/cifar100-10t-cil/er/shared/adamw0.05-vs-adam0/acc/ci}{[$-$1.2, 0.0]}
\pndef{e13d/cifar100-10t-cil/er/shared/adamw0.05-vs-adam0/acc/diff}{$-$0.6}
\pndef{e13d/cifar100-10t-cil/er/shared/adamw0.05-vs-adam0/acc/hw}{0.6}
\pndef{e13d/cifar100-10t-cil/er/shared/adamw0.05-vs-adam0/acc/n}{10}
\pndef{e13d/cifar100-10t-cil/er/shared/adamw0.05-vs-adam0/acc/p}{0.048}
\pndef{e13d/cifar100-10t-cil/er/shared/adamw0.05-vs-adam0/acc/wins}{2/10}
\pndef{e13d/cifar100-10t-cil/er/shared/adamw0.05-vs-adam0/cilunit/ci}{[$-$1.3, 0.0]}
\pndef{e13d/cifar100-10t-cil/er/shared/adamw0.05-vs-adam0/cilunit/diff}{$-$0.6}
\pndef{e13d/cifar100-10t-cil/er/shared/adamw0.05-vs-adam0/cilunit/hw}{0.7}
\pndef{e13d/cifar100-10t-cil/er/shared/adamw0.05-vs-adam0/cilunit/n}{10}
\pndef{e13d/cifar100-10t-cil/er/shared/adamw0.05-vs-adam0/cilunit/p}{0.061}
\pndef{e13d/cifar100-10t-cil/er/shared/adamw0.05-vs-adam0/cilunit/wins}{2/10}
\pndef{e13d/cifar100-10t-cil/er/shared/adamw0.05-vs-adam0/cilwa/ci}{[$-$1.5, $-$0.1]}
\pndef{e13d/cifar100-10t-cil/er/shared/adamw0.05-vs-adam0/cilwa/diff}{$-$0.8}
\pndef{e13d/cifar100-10t-cil/er/shared/adamw0.05-vs-adam0/cilwa/hw}{0.7}
\pndef{e13d/cifar100-10t-cil/er/shared/adamw0.05-vs-adam0/cilwa/n}{10}
\pndef{e13d/cifar100-10t-cil/er/shared/adamw0.05-vs-adam0/cilwa/p}{0.033}
\pndef{e13d/cifar100-10t-cil/er/shared/adamw0.05-vs-adam0/cilwa/wins}{2/10}
\pndef{e13d/cifar100-10t-cil/er/shared/adamw0.05-vs-adam0/probe/ci}{[$-$0.2, $+$0.2]}
\pndef{e13d/cifar100-10t-cil/er/shared/adamw0.05-vs-adam0/probe/diff}{0.0}
\pndef{e13d/cifar100-10t-cil/er/shared/adamw0.05-vs-adam0/probe/hw}{0.2}
\pndef{e13d/cifar100-10t-cil/er/shared/adamw0.05-vs-adam0/probe/n}{10}
\pndef{e13d/cifar100-10t-cil/er/shared/adamw0.05-vs-adam0/probe/p}{0.852}
\pndef{e13d/cifar100-10t-cil/er/shared/adamw0.05-vs-adam0/probe/wins}{4/10}
\pndef{e13d/cifar100-10t-cil/er/shared/adamw0.05-vs-adaml21e-4/acc/ci}{[$+$6.5, $+$9.6]}
\pndef{e13d/cifar100-10t-cil/er/shared/adamw0.05-vs-adaml21e-4/acc/diff}{$+$8.0}
\pndef{e13d/cifar100-10t-cil/er/shared/adamw0.05-vs-adaml21e-4/acc/hw}{1.5}
\pndef{e13d/cifar100-10t-cil/er/shared/adamw0.05-vs-adaml21e-4/acc/n}{10}
\pndef{e13d/cifar100-10t-cil/er/shared/adamw0.05-vs-adaml21e-4/acc/p}{$<$0.001}
\pndef{e13d/cifar100-10t-cil/er/shared/adamw0.05-vs-adaml21e-4/acc/wins}{10/10}
\pndef{e13d/cifar100-10t-cil/er/shared/adamw0.05-vs-adaml21e-4/cilunit/ci}{[$+$6.5, $+$9.9]}
\pndef{e13d/cifar100-10t-cil/er/shared/adamw0.05-vs-adaml21e-4/cilunit/diff}{$+$8.2}
\pndef{e13d/cifar100-10t-cil/er/shared/adamw0.05-vs-adaml21e-4/cilunit/hw}{1.7}
\pndef{e13d/cifar100-10t-cil/er/shared/adamw0.05-vs-adaml21e-4/cilunit/n}{10}
\pndef{e13d/cifar100-10t-cil/er/shared/adamw0.05-vs-adaml21e-4/cilunit/p}{$<$0.001}
\pndef{e13d/cifar100-10t-cil/er/shared/adamw0.05-vs-adaml21e-4/cilunit/wins}{10/10}
\pndef{e13d/cifar100-10t-cil/er/shared/adamw0.05-vs-adaml21e-4/cilwa/ci}{[$+$6.3, $+$9.2]}
\pndef{e13d/cifar100-10t-cil/er/shared/adamw0.05-vs-adaml21e-4/cilwa/diff}{$+$7.8}
\pndef{e13d/cifar100-10t-cil/er/shared/adamw0.05-vs-adaml21e-4/cilwa/hw}{1.4}
\pndef{e13d/cifar100-10t-cil/er/shared/adamw0.05-vs-adaml21e-4/cilwa/n}{10}
\pndef{e13d/cifar100-10t-cil/er/shared/adamw0.05-vs-adaml21e-4/cilwa/p}{$<$0.001}
\pndef{e13d/cifar100-10t-cil/er/shared/adamw0.05-vs-adaml21e-4/cilwa/wins}{10/10}
\pndef{e13d/cifar100-10t-cil/er/shared/adamw0.05-vs-adaml21e-4/probe/ci}{[$+$1.7, $+$2.6]}
\pndef{e13d/cifar100-10t-cil/er/shared/adamw0.05-vs-adaml21e-4/probe/diff}{$+$2.1}
\pndef{e13d/cifar100-10t-cil/er/shared/adamw0.05-vs-adaml21e-4/probe/hw}{0.4}
\pndef{e13d/cifar100-10t-cil/er/shared/adamw0.05-vs-adaml21e-4/probe/n}{10}
\pndef{e13d/cifar100-10t-cil/er/shared/adamw0.05-vs-adaml21e-4/probe/p}{$<$0.001}
\pndef{e13d/cifar100-10t-cil/er/shared/adamw0.05-vs-adaml21e-4/probe/wins}{10/10}
\pndef{e13d/cifar100-10t-cil/er/shared/adamw0.05-vs-adaml25e-4/acc/ci}{[$+$18.7, $+$21.9]}
\pndef{e13d/cifar100-10t-cil/er/shared/adamw0.05-vs-adaml25e-4/acc/diff}{$+$20.3}
\pndef{e13d/cifar100-10t-cil/er/shared/adamw0.05-vs-adaml25e-4/acc/hw}{1.6}
\pndef{e13d/cifar100-10t-cil/er/shared/adamw0.05-vs-adaml25e-4/acc/n}{10}
\pndef{e13d/cifar100-10t-cil/er/shared/adamw0.05-vs-adaml25e-4/acc/p}{$<$0.001}
\pndef{e13d/cifar100-10t-cil/er/shared/adamw0.05-vs-adaml25e-4/acc/wins}{10/10}
\pndef{e13d/cifar100-10t-cil/er/shared/adamw0.05-vs-adaml25e-4/cilunit/ci}{[$+$16.7, $+$19.7]}
\pndef{e13d/cifar100-10t-cil/er/shared/adamw0.05-vs-adaml25e-4/cilunit/diff}{$+$18.2}
\pndef{e13d/cifar100-10t-cil/er/shared/adamw0.05-vs-adaml25e-4/cilunit/hw}{1.5}
\pndef{e13d/cifar100-10t-cil/er/shared/adamw0.05-vs-adaml25e-4/cilunit/n}{10}
\pndef{e13d/cifar100-10t-cil/er/shared/adamw0.05-vs-adaml25e-4/cilunit/p}{$<$0.001}
\pndef{e13d/cifar100-10t-cil/er/shared/adamw0.05-vs-adaml25e-4/cilunit/wins}{10/10}
\pndef{e13d/cifar100-10t-cil/er/shared/adamw0.05-vs-adaml25e-4/cilwa/ci}{[$+$16.4, $+$19.5]}
\pndef{e13d/cifar100-10t-cil/er/shared/adamw0.05-vs-adaml25e-4/cilwa/diff}{$+$17.9}
\pndef{e13d/cifar100-10t-cil/er/shared/adamw0.05-vs-adaml25e-4/cilwa/hw}{1.5}
\pndef{e13d/cifar100-10t-cil/er/shared/adamw0.05-vs-adaml25e-4/cilwa/n}{10}
\pndef{e13d/cifar100-10t-cil/er/shared/adamw0.05-vs-adaml25e-4/cilwa/p}{$<$0.001}
\pndef{e13d/cifar100-10t-cil/er/shared/adamw0.05-vs-adaml25e-4/cilwa/wins}{10/10}
\pndef{e13d/cifar100-10t-cil/er/shared/adamw0.05-vs-adaml25e-4/probe/ci}{[$+$6.4, $+$7.9]}
\pndef{e13d/cifar100-10t-cil/er/shared/adamw0.05-vs-adaml25e-4/probe/diff}{$+$7.1}
\pndef{e13d/cifar100-10t-cil/er/shared/adamw0.05-vs-adaml25e-4/probe/hw}{0.8}
\pndef{e13d/cifar100-10t-cil/er/shared/adamw0.05-vs-adaml25e-4/probe/n}{10}
\pndef{e13d/cifar100-10t-cil/er/shared/adamw0.05-vs-adaml25e-4/probe/p}{$<$0.001}
\pndef{e13d/cifar100-10t-cil/er/shared/adamw0.05-vs-adaml25e-4/probe/wins}{10/10}
\pndef{e13d/cifar100-10t-cil/er/shared/adamw0.05-vs-sgd1e-4/acc/ci}{[$+$2.8, $+$5.1]}
\pndef{e13d/cifar100-10t-cil/er/shared/adamw0.05-vs-sgd1e-4/acc/diff}{$+$3.9}
\pndef{e13d/cifar100-10t-cil/er/shared/adamw0.05-vs-sgd1e-4/acc/hw}{1.1}
\pndef{e13d/cifar100-10t-cil/er/shared/adamw0.05-vs-sgd1e-4/acc/n}{10}
\pndef{e13d/cifar100-10t-cil/er/shared/adamw0.05-vs-sgd1e-4/acc/p}{$<$0.001}
\pndef{e13d/cifar100-10t-cil/er/shared/adamw0.05-vs-sgd1e-4/acc/wins}{10/10}
\pndef{e13d/cifar100-10t-cil/er/shared/adamw0.05-vs-sgd1e-4/cilunit/ci}{[$+$5.4, $+$8.2]}
\pndef{e13d/cifar100-10t-cil/er/shared/adamw0.05-vs-sgd1e-4/cilunit/diff}{$+$6.8}
\pndef{e13d/cifar100-10t-cil/er/shared/adamw0.05-vs-sgd1e-4/cilunit/hw}{1.4}
\pndef{e13d/cifar100-10t-cil/er/shared/adamw0.05-vs-sgd1e-4/cilunit/n}{10}
\pndef{e13d/cifar100-10t-cil/er/shared/adamw0.05-vs-sgd1e-4/cilunit/p}{$<$0.001}
\pndef{e13d/cifar100-10t-cil/er/shared/adamw0.05-vs-sgd1e-4/cilunit/wins}{10/10}
\pndef{e13d/cifar100-10t-cil/er/shared/adamw0.05-vs-sgd1e-4/cilwa/ci}{[$+$4.4, $+$7.1]}
\pndef{e13d/cifar100-10t-cil/er/shared/adamw0.05-vs-sgd1e-4/cilwa/diff}{$+$5.8}
\pndef{e13d/cifar100-10t-cil/er/shared/adamw0.05-vs-sgd1e-4/cilwa/hw}{1.3}
\pndef{e13d/cifar100-10t-cil/er/shared/adamw0.05-vs-sgd1e-4/cilwa/n}{10}
\pndef{e13d/cifar100-10t-cil/er/shared/adamw0.05-vs-sgd1e-4/cilwa/p}{$<$0.001}
\pndef{e13d/cifar100-10t-cil/er/shared/adamw0.05-vs-sgd1e-4/cilwa/wins}{10/10}
\pndef{e13d/cifar100-10t-cil/er/shared/adamw0.05-vs-sgd1e-4/probe/ci}{[$+$3.4, $+$4.8]}
\pndef{e13d/cifar100-10t-cil/er/shared/adamw0.05-vs-sgd1e-4/probe/diff}{$+$4.1}
\pndef{e13d/cifar100-10t-cil/er/shared/adamw0.05-vs-sgd1e-4/probe/hw}{0.7}
\pndef{e13d/cifar100-10t-cil/er/shared/adamw0.05-vs-sgd1e-4/probe/n}{10}
\pndef{e13d/cifar100-10t-cil/er/shared/adamw0.05-vs-sgd1e-4/probe/p}{$<$0.001}
\pndef{e13d/cifar100-10t-cil/er/shared/adamw0.05-vs-sgd1e-4/probe/wins}{10/10}
\pndef{e13d/cifar100-10t-cil/er/shared_reinit/adaml21e-4-vs-adam0/acc/ci}{[$-$5.5, $-$2.6]}
\pndef{e13d/cifar100-10t-cil/er/shared_reinit/adaml21e-4-vs-adam0/acc/diff}{$-$4.0}
\pndef{e13d/cifar100-10t-cil/er/shared_reinit/adaml21e-4-vs-adam0/acc/hw}{1.5}
\pndef{e13d/cifar100-10t-cil/er/shared_reinit/adaml21e-4-vs-adam0/acc/n}{10}
\pndef{e13d/cifar100-10t-cil/er/shared_reinit/adaml21e-4-vs-adam0/acc/p}{$<$0.001}
\pndef{e13d/cifar100-10t-cil/er/shared_reinit/adaml21e-4-vs-adam0/acc/wins}{0/10}
\pndef{e13d/cifar100-10t-cil/er/shared_reinit/adaml21e-4-vs-adam0/cilunit/ci}{[$-$5.2, $-$1.5]}
\pndef{e13d/cifar100-10t-cil/er/shared_reinit/adaml21e-4-vs-adam0/cilunit/diff}{$-$3.4}
\pndef{e13d/cifar100-10t-cil/er/shared_reinit/adaml21e-4-vs-adam0/cilunit/hw}{1.8}
\pndef{e13d/cifar100-10t-cil/er/shared_reinit/adaml21e-4-vs-adam0/cilunit/n}{10}
\pndef{e13d/cifar100-10t-cil/er/shared_reinit/adaml21e-4-vs-adam0/cilunit/p}{0.002}
\pndef{e13d/cifar100-10t-cil/er/shared_reinit/adaml21e-4-vs-adam0/cilunit/wins}{1/10}
\pndef{e13d/cifar100-10t-cil/er/shared_reinit/adaml21e-4-vs-adam0/cilwa/ci}{[$-$5.1, $-$1.5]}
\pndef{e13d/cifar100-10t-cil/er/shared_reinit/adaml21e-4-vs-adam0/cilwa/diff}{$-$3.3}
\pndef{e13d/cifar100-10t-cil/er/shared_reinit/adaml21e-4-vs-adam0/cilwa/hw}{1.8}
\pndef{e13d/cifar100-10t-cil/er/shared_reinit/adaml21e-4-vs-adam0/cilwa/n}{10}
\pndef{e13d/cifar100-10t-cil/er/shared_reinit/adaml21e-4-vs-adam0/cilwa/p}{0.002}
\pndef{e13d/cifar100-10t-cil/er/shared_reinit/adaml21e-4-vs-adam0/cilwa/wins}{1/10}
\pndef{e13d/cifar100-10t-cil/er/shared_reinit/adaml21e-4-vs-adam0/probe/ci}{[$-$1.0, 0.0]}
\pndef{e13d/cifar100-10t-cil/er/shared_reinit/adaml21e-4-vs-adam0/probe/diff}{$-$0.5}
\pndef{e13d/cifar100-10t-cil/er/shared_reinit/adaml21e-4-vs-adam0/probe/hw}{0.5}
\pndef{e13d/cifar100-10t-cil/er/shared_reinit/adaml21e-4-vs-adam0/probe/n}{10}
\pndef{e13d/cifar100-10t-cil/er/shared_reinit/adaml21e-4-vs-adam0/probe/p}{0.061}
\pndef{e13d/cifar100-10t-cil/er/shared_reinit/adaml21e-4-vs-adam0/probe/wins}{1/10}
\pndef{e13d/cifar100-10t-cil/er/shared_reinit/adaml21e-4-vs-adaml25e-4/acc/ci}{[$+$11.1, $+$14.7]}
\pndef{e13d/cifar100-10t-cil/er/shared_reinit/adaml21e-4-vs-adaml25e-4/acc/diff}{$+$12.9}
\pndef{e13d/cifar100-10t-cil/er/shared_reinit/adaml21e-4-vs-adaml25e-4/acc/hw}{1.8}
\pndef{e13d/cifar100-10t-cil/er/shared_reinit/adaml21e-4-vs-adaml25e-4/acc/n}{10}
\pndef{e13d/cifar100-10t-cil/er/shared_reinit/adaml21e-4-vs-adaml25e-4/acc/p}{$<$0.001}
\pndef{e13d/cifar100-10t-cil/er/shared_reinit/adaml21e-4-vs-adaml25e-4/acc/wins}{10/10}
\pndef{e13d/cifar100-10t-cil/er/shared_reinit/adaml21e-4-vs-adaml25e-4/cilunit/ci}{[$+$10.2, $+$13.0]}
\pndef{e13d/cifar100-10t-cil/er/shared_reinit/adaml21e-4-vs-adaml25e-4/cilunit/diff}{$+$11.6}
\pndef{e13d/cifar100-10t-cil/er/shared_reinit/adaml21e-4-vs-adaml25e-4/cilunit/hw}{1.4}
\pndef{e13d/cifar100-10t-cil/er/shared_reinit/adaml21e-4-vs-adaml25e-4/cilunit/n}{10}
\pndef{e13d/cifar100-10t-cil/er/shared_reinit/adaml21e-4-vs-adaml25e-4/cilunit/p}{$<$0.001}
\pndef{e13d/cifar100-10t-cil/er/shared_reinit/adaml21e-4-vs-adaml25e-4/cilunit/wins}{10/10}
\pndef{e13d/cifar100-10t-cil/er/shared_reinit/adaml21e-4-vs-adaml25e-4/cilwa/ci}{[$+$10.0, $+$12.8]}
\pndef{e13d/cifar100-10t-cil/er/shared_reinit/adaml21e-4-vs-adaml25e-4/cilwa/diff}{$+$11.4}
\pndef{e13d/cifar100-10t-cil/er/shared_reinit/adaml21e-4-vs-adaml25e-4/cilwa/hw}{1.4}
\pndef{e13d/cifar100-10t-cil/er/shared_reinit/adaml21e-4-vs-adaml25e-4/cilwa/n}{10}
\pndef{e13d/cifar100-10t-cil/er/shared_reinit/adaml21e-4-vs-adaml25e-4/cilwa/p}{$<$0.001}
\pndef{e13d/cifar100-10t-cil/er/shared_reinit/adaml21e-4-vs-adaml25e-4/cilwa/wins}{10/10}
\pndef{e13d/cifar100-10t-cil/er/shared_reinit/adaml21e-4-vs-adaml25e-4/probe/ci}{[$+$3.8, $+$5.3]}
\pndef{e13d/cifar100-10t-cil/er/shared_reinit/adaml21e-4-vs-adaml25e-4/probe/diff}{$+$4.5}
\pndef{e13d/cifar100-10t-cil/er/shared_reinit/adaml21e-4-vs-adaml25e-4/probe/hw}{0.7}
\pndef{e13d/cifar100-10t-cil/er/shared_reinit/adaml21e-4-vs-adaml25e-4/probe/n}{10}
\pndef{e13d/cifar100-10t-cil/er/shared_reinit/adaml21e-4-vs-adaml25e-4/probe/p}{$<$0.001}
\pndef{e13d/cifar100-10t-cil/er/shared_reinit/adaml21e-4-vs-adaml25e-4/probe/wins}{10/10}
\pndef{e13d/cifar100-10t-cil/er/shared_reinit/adaml21e-4-vs-adamw0.05/acc/ci}{[$-$4.7, $-$1.8]}
\pndef{e13d/cifar100-10t-cil/er/shared_reinit/adaml21e-4-vs-adamw0.05/acc/diff}{$-$3.2}
\pndef{e13d/cifar100-10t-cil/er/shared_reinit/adaml21e-4-vs-adamw0.05/acc/hw}{1.5}
\pndef{e13d/cifar100-10t-cil/er/shared_reinit/adaml21e-4-vs-adamw0.05/acc/n}{10}
\pndef{e13d/cifar100-10t-cil/er/shared_reinit/adaml21e-4-vs-adamw0.05/acc/p}{$<$0.001}
\pndef{e13d/cifar100-10t-cil/er/shared_reinit/adaml21e-4-vs-adamw0.05/acc/wins}{1/10}
\pndef{e13d/cifar100-10t-cil/er/shared_reinit/adaml21e-4-vs-adamw0.05/cilunit/ci}{[$-$4.1, $-$0.4]}
\pndef{e13d/cifar100-10t-cil/er/shared_reinit/adaml21e-4-vs-adamw0.05/cilunit/diff}{$-$2.3}
\pndef{e13d/cifar100-10t-cil/er/shared_reinit/adaml21e-4-vs-adamw0.05/cilunit/hw}{1.8}
\pndef{e13d/cifar100-10t-cil/er/shared_reinit/adaml21e-4-vs-adamw0.05/cilunit/n}{10}
\pndef{e13d/cifar100-10t-cil/er/shared_reinit/adaml21e-4-vs-adamw0.05/cilunit/p}{0.020}
\pndef{e13d/cifar100-10t-cil/er/shared_reinit/adaml21e-4-vs-adamw0.05/cilunit/wins}{2/10}
\pndef{e13d/cifar100-10t-cil/er/shared_reinit/adaml21e-4-vs-adamw0.05/cilwa/ci}{[$-$4.0, $-$0.5]}
\pndef{e13d/cifar100-10t-cil/er/shared_reinit/adaml21e-4-vs-adamw0.05/cilwa/diff}{$-$2.3}
\pndef{e13d/cifar100-10t-cil/er/shared_reinit/adaml21e-4-vs-adamw0.05/cilwa/hw}{1.8}
\pndef{e13d/cifar100-10t-cil/er/shared_reinit/adaml21e-4-vs-adamw0.05/cilwa/n}{10}
\pndef{e13d/cifar100-10t-cil/er/shared_reinit/adaml21e-4-vs-adamw0.05/cilwa/p}{0.018}
\pndef{e13d/cifar100-10t-cil/er/shared_reinit/adaml21e-4-vs-adamw0.05/cilwa/wins}{2/10}
\pndef{e13d/cifar100-10t-cil/er/shared_reinit/adaml21e-4-vs-adamw0.05/probe/ci}{[$-$1.2, $-$0.4]}
\pndef{e13d/cifar100-10t-cil/er/shared_reinit/adaml21e-4-vs-adamw0.05/probe/diff}{$-$0.8}
\pndef{e13d/cifar100-10t-cil/er/shared_reinit/adaml21e-4-vs-adamw0.05/probe/hw}{0.4}
\pndef{e13d/cifar100-10t-cil/er/shared_reinit/adaml21e-4-vs-adamw0.05/probe/n}{10}
\pndef{e13d/cifar100-10t-cil/er/shared_reinit/adaml21e-4-vs-adamw0.05/probe/p}{0.002}
\pndef{e13d/cifar100-10t-cil/er/shared_reinit/adaml21e-4-vs-adamw0.05/probe/wins}{0/10}
\pndef{e13d/cifar100-10t-cil/er/shared_reinit/adaml21e-4-vs-sgd1e-4/acc/ci}{[$-$0.8, $+$2.6]}
\pndef{e13d/cifar100-10t-cil/er/shared_reinit/adaml21e-4-vs-sgd1e-4/acc/diff}{$+$0.9}
\pndef{e13d/cifar100-10t-cil/er/shared_reinit/adaml21e-4-vs-sgd1e-4/acc/hw}{1.7}
\pndef{e13d/cifar100-10t-cil/er/shared_reinit/adaml21e-4-vs-sgd1e-4/acc/n}{10}
\pndef{e13d/cifar100-10t-cil/er/shared_reinit/adaml21e-4-vs-sgd1e-4/acc/p}{0.253}
\pndef{e13d/cifar100-10t-cil/er/shared_reinit/adaml21e-4-vs-sgd1e-4/acc/wins}{7/10}
\pndef{e13d/cifar100-10t-cil/er/shared_reinit/adaml21e-4-vs-sgd1e-4/cilunit/ci}{[$+$2.8, $+$6.2]}
\pndef{e13d/cifar100-10t-cil/er/shared_reinit/adaml21e-4-vs-sgd1e-4/cilunit/diff}{$+$4.5}
\pndef{e13d/cifar100-10t-cil/er/shared_reinit/adaml21e-4-vs-sgd1e-4/cilunit/hw}{1.7}
\pndef{e13d/cifar100-10t-cil/er/shared_reinit/adaml21e-4-vs-sgd1e-4/cilunit/n}{10}
\pndef{e13d/cifar100-10t-cil/er/shared_reinit/adaml21e-4-vs-sgd1e-4/cilunit/p}{$<$0.001}
\pndef{e13d/cifar100-10t-cil/er/shared_reinit/adaml21e-4-vs-sgd1e-4/cilunit/wins}{10/10}
\pndef{e13d/cifar100-10t-cil/er/shared_reinit/adaml21e-4-vs-sgd1e-4/cilwa/ci}{[$+$1.5, $+$5.2]}
\pndef{e13d/cifar100-10t-cil/er/shared_reinit/adaml21e-4-vs-sgd1e-4/cilwa/diff}{$+$3.3}
\pndef{e13d/cifar100-10t-cil/er/shared_reinit/adaml21e-4-vs-sgd1e-4/cilwa/hw}{1.8}
\pndef{e13d/cifar100-10t-cil/er/shared_reinit/adaml21e-4-vs-sgd1e-4/cilwa/n}{10}
\pndef{e13d/cifar100-10t-cil/er/shared_reinit/adaml21e-4-vs-sgd1e-4/cilwa/p}{0.003}
\pndef{e13d/cifar100-10t-cil/er/shared_reinit/adaml21e-4-vs-sgd1e-4/cilwa/wins}{10/10}
\pndef{e13d/cifar100-10t-cil/er/shared_reinit/adaml21e-4-vs-sgd1e-4/probe/ci}{[$+$3.2, $+$4.4]}
\pndef{e13d/cifar100-10t-cil/er/shared_reinit/adaml21e-4-vs-sgd1e-4/probe/diff}{$+$3.8}
\pndef{e13d/cifar100-10t-cil/er/shared_reinit/adaml21e-4-vs-sgd1e-4/probe/hw}{0.6}
\pndef{e13d/cifar100-10t-cil/er/shared_reinit/adaml21e-4-vs-sgd1e-4/probe/n}{10}
\pndef{e13d/cifar100-10t-cil/er/shared_reinit/adaml21e-4-vs-sgd1e-4/probe/p}{$<$0.001}
\pndef{e13d/cifar100-10t-cil/er/shared_reinit/adaml21e-4-vs-sgd1e-4/probe/wins}{10/10}
\pndef{e13d/cifar100-10t-cil/er/shared_reinit/adaml25e-4-vs-adam0/acc/ci}{[$-$19.4, $-$14.4]}
\pndef{e13d/cifar100-10t-cil/er/shared_reinit/adaml25e-4-vs-adam0/acc/diff}{$-$16.9}
\pndef{e13d/cifar100-10t-cil/er/shared_reinit/adaml25e-4-vs-adam0/acc/hw}{2.5}
\pndef{e13d/cifar100-10t-cil/er/shared_reinit/adaml25e-4-vs-adam0/acc/n}{10}
\pndef{e13d/cifar100-10t-cil/er/shared_reinit/adaml25e-4-vs-adam0/acc/p}{$<$0.001}
\pndef{e13d/cifar100-10t-cil/er/shared_reinit/adaml25e-4-vs-adam0/acc/wins}{0/10}
\pndef{e13d/cifar100-10t-cil/er/shared_reinit/adaml25e-4-vs-adam0/cilunit/ci}{[$-$17.2, $-$12.8]}
\pndef{e13d/cifar100-10t-cil/er/shared_reinit/adaml25e-4-vs-adam0/cilunit/diff}{$-$15.0}
\pndef{e13d/cifar100-10t-cil/er/shared_reinit/adaml25e-4-vs-adam0/cilunit/hw}{2.2}
\pndef{e13d/cifar100-10t-cil/er/shared_reinit/adaml25e-4-vs-adam0/cilunit/n}{10}
\pndef{e13d/cifar100-10t-cil/er/shared_reinit/adaml25e-4-vs-adam0/cilunit/p}{$<$0.001}
\pndef{e13d/cifar100-10t-cil/er/shared_reinit/adaml25e-4-vs-adam0/cilunit/wins}{0/10}
\pndef{e13d/cifar100-10t-cil/er/shared_reinit/adaml25e-4-vs-adam0/cilwa/ci}{[$-$16.9, $-$12.5]}
\pndef{e13d/cifar100-10t-cil/er/shared_reinit/adaml25e-4-vs-adam0/cilwa/diff}{$-$14.7}
\pndef{e13d/cifar100-10t-cil/er/shared_reinit/adaml25e-4-vs-adam0/cilwa/hw}{2.2}
\pndef{e13d/cifar100-10t-cil/er/shared_reinit/adaml25e-4-vs-adam0/cilwa/n}{10}
\pndef{e13d/cifar100-10t-cil/er/shared_reinit/adaml25e-4-vs-adam0/cilwa/p}{$<$0.001}
\pndef{e13d/cifar100-10t-cil/er/shared_reinit/adaml25e-4-vs-adam0/cilwa/wins}{0/10}
\pndef{e13d/cifar100-10t-cil/er/shared_reinit/adaml25e-4-vs-adam0/probe/ci}{[$-$5.7, $-$4.4]}
\pndef{e13d/cifar100-10t-cil/er/shared_reinit/adaml25e-4-vs-adam0/probe/diff}{$-$5.0}
\pndef{e13d/cifar100-10t-cil/er/shared_reinit/adaml25e-4-vs-adam0/probe/hw}{0.6}
\pndef{e13d/cifar100-10t-cil/er/shared_reinit/adaml25e-4-vs-adam0/probe/n}{10}
\pndef{e13d/cifar100-10t-cil/er/shared_reinit/adaml25e-4-vs-adam0/probe/p}{$<$0.001}
\pndef{e13d/cifar100-10t-cil/er/shared_reinit/adaml25e-4-vs-adam0/probe/wins}{0/10}
\pndef{e13d/cifar100-10t-cil/er/shared_reinit/adaml25e-4-vs-adaml21e-4/acc/ci}{[$-$14.7, $-$11.1]}
\pndef{e13d/cifar100-10t-cil/er/shared_reinit/adaml25e-4-vs-adaml21e-4/acc/diff}{$-$12.9}
\pndef{e13d/cifar100-10t-cil/er/shared_reinit/adaml25e-4-vs-adaml21e-4/acc/hw}{1.8}
\pndef{e13d/cifar100-10t-cil/er/shared_reinit/adaml25e-4-vs-adaml21e-4/acc/n}{10}
\pndef{e13d/cifar100-10t-cil/er/shared_reinit/adaml25e-4-vs-adaml21e-4/acc/p}{$<$0.001}
\pndef{e13d/cifar100-10t-cil/er/shared_reinit/adaml25e-4-vs-adaml21e-4/acc/wins}{0/10}
\pndef{e13d/cifar100-10t-cil/er/shared_reinit/adaml25e-4-vs-adaml21e-4/cilunit/ci}{[$-$13.0, $-$10.2]}
\pndef{e13d/cifar100-10t-cil/er/shared_reinit/adaml25e-4-vs-adaml21e-4/cilunit/diff}{$-$11.6}
\pndef{e13d/cifar100-10t-cil/er/shared_reinit/adaml25e-4-vs-adaml21e-4/cilunit/hw}{1.4}
\pndef{e13d/cifar100-10t-cil/er/shared_reinit/adaml25e-4-vs-adaml21e-4/cilunit/n}{10}
\pndef{e13d/cifar100-10t-cil/er/shared_reinit/adaml25e-4-vs-adaml21e-4/cilunit/p}{$<$0.001}
\pndef{e13d/cifar100-10t-cil/er/shared_reinit/adaml25e-4-vs-adaml21e-4/cilunit/wins}{0/10}
\pndef{e13d/cifar100-10t-cil/er/shared_reinit/adaml25e-4-vs-adaml21e-4/cilwa/ci}{[$-$12.8, $-$10.0]}
\pndef{e13d/cifar100-10t-cil/er/shared_reinit/adaml25e-4-vs-adaml21e-4/cilwa/diff}{$-$11.4}
\pndef{e13d/cifar100-10t-cil/er/shared_reinit/adaml25e-4-vs-adaml21e-4/cilwa/hw}{1.4}
\pndef{e13d/cifar100-10t-cil/er/shared_reinit/adaml25e-4-vs-adaml21e-4/cilwa/n}{10}
\pndef{e13d/cifar100-10t-cil/er/shared_reinit/adaml25e-4-vs-adaml21e-4/cilwa/p}{$<$0.001}
\pndef{e13d/cifar100-10t-cil/er/shared_reinit/adaml25e-4-vs-adaml21e-4/cilwa/wins}{0/10}
\pndef{e13d/cifar100-10t-cil/er/shared_reinit/adaml25e-4-vs-adaml21e-4/probe/ci}{[$-$5.3, $-$3.8]}
\pndef{e13d/cifar100-10t-cil/er/shared_reinit/adaml25e-4-vs-adaml21e-4/probe/diff}{$-$4.5}
\pndef{e13d/cifar100-10t-cil/er/shared_reinit/adaml25e-4-vs-adaml21e-4/probe/hw}{0.7}
\pndef{e13d/cifar100-10t-cil/er/shared_reinit/adaml25e-4-vs-adaml21e-4/probe/n}{10}
\pndef{e13d/cifar100-10t-cil/er/shared_reinit/adaml25e-4-vs-adaml21e-4/probe/p}{$<$0.001}
\pndef{e13d/cifar100-10t-cil/er/shared_reinit/adaml25e-4-vs-adaml21e-4/probe/wins}{0/10}
\pndef{e13d/cifar100-10t-cil/er/shared_reinit/adaml25e-4-vs-adamw0.05/acc/ci}{[$-$18.7, $-$13.6]}
\pndef{e13d/cifar100-10t-cil/er/shared_reinit/adaml25e-4-vs-adamw0.05/acc/diff}{$-$16.2}
\pndef{e13d/cifar100-10t-cil/er/shared_reinit/adaml25e-4-vs-adamw0.05/acc/hw}{2.6}
\pndef{e13d/cifar100-10t-cil/er/shared_reinit/adaml25e-4-vs-adamw0.05/acc/n}{10}
\pndef{e13d/cifar100-10t-cil/er/shared_reinit/adaml25e-4-vs-adamw0.05/acc/p}{$<$0.001}
\pndef{e13d/cifar100-10t-cil/er/shared_reinit/adaml25e-4-vs-adamw0.05/acc/wins}{0/10}
\pndef{e13d/cifar100-10t-cil/er/shared_reinit/adaml25e-4-vs-adamw0.05/cilunit/ci}{[$-$16.3, $-$11.5]}
\pndef{e13d/cifar100-10t-cil/er/shared_reinit/adaml25e-4-vs-adamw0.05/cilunit/diff}{$-$13.9}
\pndef{e13d/cifar100-10t-cil/er/shared_reinit/adaml25e-4-vs-adamw0.05/cilunit/hw}{2.4}
\pndef{e13d/cifar100-10t-cil/er/shared_reinit/adaml25e-4-vs-adamw0.05/cilunit/n}{10}
\pndef{e13d/cifar100-10t-cil/er/shared_reinit/adaml25e-4-vs-adamw0.05/cilunit/p}{$<$0.001}
\pndef{e13d/cifar100-10t-cil/er/shared_reinit/adaml25e-4-vs-adamw0.05/cilunit/wins}{0/10}
\pndef{e13d/cifar100-10t-cil/er/shared_reinit/adaml25e-4-vs-adamw0.05/cilwa/ci}{[$-$16.1, $-$11.2]}
\pndef{e13d/cifar100-10t-cil/er/shared_reinit/adaml25e-4-vs-adamw0.05/cilwa/diff}{$-$13.7}
\pndef{e13d/cifar100-10t-cil/er/shared_reinit/adaml25e-4-vs-adamw0.05/cilwa/hw}{2.4}
\pndef{e13d/cifar100-10t-cil/er/shared_reinit/adaml25e-4-vs-adamw0.05/cilwa/n}{10}
\pndef{e13d/cifar100-10t-cil/er/shared_reinit/adaml25e-4-vs-adamw0.05/cilwa/p}{$<$0.001}
\pndef{e13d/cifar100-10t-cil/er/shared_reinit/adaml25e-4-vs-adamw0.05/cilwa/wins}{0/10}
\pndef{e13d/cifar100-10t-cil/er/shared_reinit/adaml25e-4-vs-adamw0.05/probe/ci}{[$-$6.1, $-$4.5]}
\pndef{e13d/cifar100-10t-cil/er/shared_reinit/adaml25e-4-vs-adamw0.05/probe/diff}{$-$5.3}
\pndef{e13d/cifar100-10t-cil/er/shared_reinit/adaml25e-4-vs-adamw0.05/probe/hw}{0.8}
\pndef{e13d/cifar100-10t-cil/er/shared_reinit/adaml25e-4-vs-adamw0.05/probe/n}{10}
\pndef{e13d/cifar100-10t-cil/er/shared_reinit/adaml25e-4-vs-adamw0.05/probe/p}{$<$0.001}
\pndef{e13d/cifar100-10t-cil/er/shared_reinit/adaml25e-4-vs-adamw0.05/probe/wins}{0/10}
\pndef{e13d/cifar100-10t-cil/er/shared_reinit/adaml25e-4-vs-sgd1e-4/acc/ci}{[$-$14.9, $-$9.2]}
\pndef{e13d/cifar100-10t-cil/er/shared_reinit/adaml25e-4-vs-sgd1e-4/acc/diff}{$-$12.0}
\pndef{e13d/cifar100-10t-cil/er/shared_reinit/adaml25e-4-vs-sgd1e-4/acc/hw}{2.9}
\pndef{e13d/cifar100-10t-cil/er/shared_reinit/adaml25e-4-vs-sgd1e-4/acc/n}{10}
\pndef{e13d/cifar100-10t-cil/er/shared_reinit/adaml25e-4-vs-sgd1e-4/acc/p}{$<$0.001}
\pndef{e13d/cifar100-10t-cil/er/shared_reinit/adaml25e-4-vs-sgd1e-4/acc/wins}{0/10}
\pndef{e13d/cifar100-10t-cil/er/shared_reinit/adaml25e-4-vs-sgd1e-4/cilunit/ci}{[$-$9.0, $-$5.2]}
\pndef{e13d/cifar100-10t-cil/er/shared_reinit/adaml25e-4-vs-sgd1e-4/cilunit/diff}{$-$7.1}
\pndef{e13d/cifar100-10t-cil/er/shared_reinit/adaml25e-4-vs-sgd1e-4/cilunit/hw}{1.9}
\pndef{e13d/cifar100-10t-cil/er/shared_reinit/adaml25e-4-vs-sgd1e-4/cilunit/n}{10}
\pndef{e13d/cifar100-10t-cil/er/shared_reinit/adaml25e-4-vs-sgd1e-4/cilunit/p}{$<$0.001}
\pndef{e13d/cifar100-10t-cil/er/shared_reinit/adaml25e-4-vs-sgd1e-4/cilunit/wins}{0/10}
\pndef{e13d/cifar100-10t-cil/er/shared_reinit/adaml25e-4-vs-sgd1e-4/cilwa/ci}{[$-$10.4, $-$5.8]}
\pndef{e13d/cifar100-10t-cil/er/shared_reinit/adaml25e-4-vs-sgd1e-4/cilwa/diff}{$-$8.1}
\pndef{e13d/cifar100-10t-cil/er/shared_reinit/adaml25e-4-vs-sgd1e-4/cilwa/hw}{2.3}
\pndef{e13d/cifar100-10t-cil/er/shared_reinit/adaml25e-4-vs-sgd1e-4/cilwa/n}{10}
\pndef{e13d/cifar100-10t-cil/er/shared_reinit/adaml25e-4-vs-sgd1e-4/cilwa/p}{$<$0.001}
\pndef{e13d/cifar100-10t-cil/er/shared_reinit/adaml25e-4-vs-sgd1e-4/cilwa/wins}{0/10}
\pndef{e13d/cifar100-10t-cil/er/shared_reinit/adaml25e-4-vs-sgd1e-4/probe/ci}{[$-$1.7, $+$0.3]}
\pndef{e13d/cifar100-10t-cil/er/shared_reinit/adaml25e-4-vs-sgd1e-4/probe/diff}{$-$0.7}
\pndef{e13d/cifar100-10t-cil/er/shared_reinit/adaml25e-4-vs-sgd1e-4/probe/hw}{1.0}
\pndef{e13d/cifar100-10t-cil/er/shared_reinit/adaml25e-4-vs-sgd1e-4/probe/n}{10}
\pndef{e13d/cifar100-10t-cil/er/shared_reinit/adaml25e-4-vs-sgd1e-4/probe/p}{0.128}
\pndef{e13d/cifar100-10t-cil/er/shared_reinit/adaml25e-4-vs-sgd1e-4/probe/wins}{3/10}
\pndef{e13d/cifar100-10t-cil/er/shared_reinit/adamw0.05-vs-adam0/acc/ci}{[$-$1.4, $-$0.2]}
\pndef{e13d/cifar100-10t-cil/er/shared_reinit/adamw0.05-vs-adam0/acc/diff}{$-$0.8}
\pndef{e13d/cifar100-10t-cil/er/shared_reinit/adamw0.05-vs-adam0/acc/hw}{0.6}
\pndef{e13d/cifar100-10t-cil/er/shared_reinit/adamw0.05-vs-adam0/acc/n}{10}
\pndef{e13d/cifar100-10t-cil/er/shared_reinit/adamw0.05-vs-adam0/acc/p}{0.019}
\pndef{e13d/cifar100-10t-cil/er/shared_reinit/adamw0.05-vs-adam0/acc/wins}{2/10}
\pndef{e13d/cifar100-10t-cil/er/shared_reinit/adamw0.05-vs-adam0/cilunit/ci}{[$-$1.8, $-$0.3]}
\pndef{e13d/cifar100-10t-cil/er/shared_reinit/adamw0.05-vs-adam0/cilunit/diff}{$-$1.1}
\pndef{e13d/cifar100-10t-cil/er/shared_reinit/adamw0.05-vs-adam0/cilunit/hw}{0.7}
\pndef{e13d/cifar100-10t-cil/er/shared_reinit/adamw0.05-vs-adam0/cilunit/n}{10}
\pndef{e13d/cifar100-10t-cil/er/shared_reinit/adamw0.05-vs-adam0/cilunit/p}{0.009}
\pndef{e13d/cifar100-10t-cil/er/shared_reinit/adamw0.05-vs-adam0/cilunit/wins}{1/10}
\pndef{e13d/cifar100-10t-cil/er/shared_reinit/adamw0.05-vs-adam0/cilwa/ci}{[$-$1.8, $-$0.3]}
\pndef{e13d/cifar100-10t-cil/er/shared_reinit/adamw0.05-vs-adam0/cilwa/diff}{$-$1.0}
\pndef{e13d/cifar100-10t-cil/er/shared_reinit/adamw0.05-vs-adam0/cilwa/hw}{0.8}
\pndef{e13d/cifar100-10t-cil/er/shared_reinit/adamw0.05-vs-adam0/cilwa/n}{10}
\pndef{e13d/cifar100-10t-cil/er/shared_reinit/adamw0.05-vs-adam0/cilwa/p}{0.013}
\pndef{e13d/cifar100-10t-cil/er/shared_reinit/adamw0.05-vs-adam0/cilwa/wins}{2/10}
\pndef{e13d/cifar100-10t-cil/er/shared_reinit/adamw0.05-vs-adam0/probe/ci}{[$-$0.2, $+$0.8]}
\pndef{e13d/cifar100-10t-cil/er/shared_reinit/adamw0.05-vs-adam0/probe/diff}{$+$0.3}
\pndef{e13d/cifar100-10t-cil/er/shared_reinit/adamw0.05-vs-adam0/probe/hw}{0.5}
\pndef{e13d/cifar100-10t-cil/er/shared_reinit/adamw0.05-vs-adam0/probe/n}{10}
\pndef{e13d/cifar100-10t-cil/er/shared_reinit/adamw0.05-vs-adam0/probe/p}{0.230}
\pndef{e13d/cifar100-10t-cil/er/shared_reinit/adamw0.05-vs-adam0/probe/wins}{8/10}
\pndef{e13d/cifar100-10t-cil/er/shared_reinit/adamw0.05-vs-adaml21e-4/acc/ci}{[$+$1.8, $+$4.7]}
\pndef{e13d/cifar100-10t-cil/er/shared_reinit/adamw0.05-vs-adaml21e-4/acc/diff}{$+$3.2}
\pndef{e13d/cifar100-10t-cil/er/shared_reinit/adamw0.05-vs-adaml21e-4/acc/hw}{1.5}
\pndef{e13d/cifar100-10t-cil/er/shared_reinit/adamw0.05-vs-adaml21e-4/acc/n}{10}
\pndef{e13d/cifar100-10t-cil/er/shared_reinit/adamw0.05-vs-adaml21e-4/acc/p}{$<$0.001}
\pndef{e13d/cifar100-10t-cil/er/shared_reinit/adamw0.05-vs-adaml21e-4/acc/wins}{9/10}
\pndef{e13d/cifar100-10t-cil/er/shared_reinit/adamw0.05-vs-adaml21e-4/cilunit/ci}{[$+$0.4, $+$4.1]}
\pndef{e13d/cifar100-10t-cil/er/shared_reinit/adamw0.05-vs-adaml21e-4/cilunit/diff}{$+$2.3}
\pndef{e13d/cifar100-10t-cil/er/shared_reinit/adamw0.05-vs-adaml21e-4/cilunit/hw}{1.8}
\pndef{e13d/cifar100-10t-cil/er/shared_reinit/adamw0.05-vs-adaml21e-4/cilunit/n}{10}
\pndef{e13d/cifar100-10t-cil/er/shared_reinit/adamw0.05-vs-adaml21e-4/cilunit/p}{0.020}
\pndef{e13d/cifar100-10t-cil/er/shared_reinit/adamw0.05-vs-adaml21e-4/cilunit/wins}{8/10}
\pndef{e13d/cifar100-10t-cil/er/shared_reinit/adamw0.05-vs-adaml21e-4/cilwa/ci}{[$+$0.5, $+$4.0]}
\pndef{e13d/cifar100-10t-cil/er/shared_reinit/adamw0.05-vs-adaml21e-4/cilwa/diff}{$+$2.3}
\pndef{e13d/cifar100-10t-cil/er/shared_reinit/adamw0.05-vs-adaml21e-4/cilwa/hw}{1.8}
\pndef{e13d/cifar100-10t-cil/er/shared_reinit/adamw0.05-vs-adaml21e-4/cilwa/n}{10}
\pndef{e13d/cifar100-10t-cil/er/shared_reinit/adamw0.05-vs-adaml21e-4/cilwa/p}{0.018}
\pndef{e13d/cifar100-10t-cil/er/shared_reinit/adamw0.05-vs-adaml21e-4/cilwa/wins}{8/10}
\pndef{e13d/cifar100-10t-cil/er/shared_reinit/adamw0.05-vs-adaml21e-4/probe/ci}{[$+$0.4, $+$1.2]}
\pndef{e13d/cifar100-10t-cil/er/shared_reinit/adamw0.05-vs-adaml21e-4/probe/diff}{$+$0.8}
\pndef{e13d/cifar100-10t-cil/er/shared_reinit/adamw0.05-vs-adaml21e-4/probe/hw}{0.4}
\pndef{e13d/cifar100-10t-cil/er/shared_reinit/adamw0.05-vs-adaml21e-4/probe/n}{10}
\pndef{e13d/cifar100-10t-cil/er/shared_reinit/adamw0.05-vs-adaml21e-4/probe/p}{0.002}
\pndef{e13d/cifar100-10t-cil/er/shared_reinit/adamw0.05-vs-adaml21e-4/probe/wins}{10/10}
\pndef{e13d/cifar100-10t-cil/er/shared_reinit/adamw0.05-vs-adaml25e-4/acc/ci}{[$+$13.6, $+$18.7]}
\pndef{e13d/cifar100-10t-cil/er/shared_reinit/adamw0.05-vs-adaml25e-4/acc/diff}{$+$16.2}
\pndef{e13d/cifar100-10t-cil/er/shared_reinit/adamw0.05-vs-adaml25e-4/acc/hw}{2.6}
\pndef{e13d/cifar100-10t-cil/er/shared_reinit/adamw0.05-vs-adaml25e-4/acc/n}{10}
\pndef{e13d/cifar100-10t-cil/er/shared_reinit/adamw0.05-vs-adaml25e-4/acc/p}{$<$0.001}
\pndef{e13d/cifar100-10t-cil/er/shared_reinit/adamw0.05-vs-adaml25e-4/acc/wins}{10/10}
\pndef{e13d/cifar100-10t-cil/er/shared_reinit/adamw0.05-vs-adaml25e-4/cilunit/ci}{[$+$11.5, $+$16.3]}
\pndef{e13d/cifar100-10t-cil/er/shared_reinit/adamw0.05-vs-adaml25e-4/cilunit/diff}{$+$13.9}
\pndef{e13d/cifar100-10t-cil/er/shared_reinit/adamw0.05-vs-adaml25e-4/cilunit/hw}{2.4}
\pndef{e13d/cifar100-10t-cil/er/shared_reinit/adamw0.05-vs-adaml25e-4/cilunit/n}{10}
\pndef{e13d/cifar100-10t-cil/er/shared_reinit/adamw0.05-vs-adaml25e-4/cilunit/p}{$<$0.001}
\pndef{e13d/cifar100-10t-cil/er/shared_reinit/adamw0.05-vs-adaml25e-4/cilunit/wins}{10/10}
\pndef{e13d/cifar100-10t-cil/er/shared_reinit/adamw0.05-vs-adaml25e-4/cilwa/ci}{[$+$11.2, $+$16.1]}
\pndef{e13d/cifar100-10t-cil/er/shared_reinit/adamw0.05-vs-adaml25e-4/cilwa/diff}{$+$13.7}
\pndef{e13d/cifar100-10t-cil/er/shared_reinit/adamw0.05-vs-adaml25e-4/cilwa/hw}{2.4}
\pndef{e13d/cifar100-10t-cil/er/shared_reinit/adamw0.05-vs-adaml25e-4/cilwa/n}{10}
\pndef{e13d/cifar100-10t-cil/er/shared_reinit/adamw0.05-vs-adaml25e-4/cilwa/p}{$<$0.001}
\pndef{e13d/cifar100-10t-cil/er/shared_reinit/adamw0.05-vs-adaml25e-4/cilwa/wins}{10/10}
\pndef{e13d/cifar100-10t-cil/er/shared_reinit/adamw0.05-vs-adaml25e-4/probe/ci}{[$+$4.5, $+$6.1]}
\pndef{e13d/cifar100-10t-cil/er/shared_reinit/adamw0.05-vs-adaml25e-4/probe/diff}{$+$5.3}
\pndef{e13d/cifar100-10t-cil/er/shared_reinit/adamw0.05-vs-adaml25e-4/probe/hw}{0.8}
\pndef{e13d/cifar100-10t-cil/er/shared_reinit/adamw0.05-vs-adaml25e-4/probe/n}{10}
\pndef{e13d/cifar100-10t-cil/er/shared_reinit/adamw0.05-vs-adaml25e-4/probe/p}{$<$0.001}
\pndef{e13d/cifar100-10t-cil/er/shared_reinit/adamw0.05-vs-adaml25e-4/probe/wins}{10/10}
\pndef{e13d/cifar100-10t-cil/er/shared_reinit/adamw0.05-vs-sgd1e-4/acc/ci}{[$+$3.4, $+$4.9]}
\pndef{e13d/cifar100-10t-cil/er/shared_reinit/adamw0.05-vs-sgd1e-4/acc/diff}{$+$4.1}
\pndef{e13d/cifar100-10t-cil/er/shared_reinit/adamw0.05-vs-sgd1e-4/acc/hw}{0.8}
\pndef{e13d/cifar100-10t-cil/er/shared_reinit/adamw0.05-vs-sgd1e-4/acc/n}{10}
\pndef{e13d/cifar100-10t-cil/er/shared_reinit/adamw0.05-vs-sgd1e-4/acc/p}{$<$0.001}
\pndef{e13d/cifar100-10t-cil/er/shared_reinit/adamw0.05-vs-sgd1e-4/acc/wins}{10/10}
\pndef{e13d/cifar100-10t-cil/er/shared_reinit/adamw0.05-vs-sgd1e-4/cilunit/ci}{[$+$5.7, $+$8.0]}
\pndef{e13d/cifar100-10t-cil/er/shared_reinit/adamw0.05-vs-sgd1e-4/cilunit/diff}{$+$6.8}
\pndef{e13d/cifar100-10t-cil/er/shared_reinit/adamw0.05-vs-sgd1e-4/cilunit/hw}{1.1}
\pndef{e13d/cifar100-10t-cil/er/shared_reinit/adamw0.05-vs-sgd1e-4/cilunit/n}{10}
\pndef{e13d/cifar100-10t-cil/er/shared_reinit/adamw0.05-vs-sgd1e-4/cilunit/p}{$<$0.001}
\pndef{e13d/cifar100-10t-cil/er/shared_reinit/adamw0.05-vs-sgd1e-4/cilunit/wins}{10/10}
\pndef{e13d/cifar100-10t-cil/er/shared_reinit/adamw0.05-vs-sgd1e-4/cilwa/ci}{[$+$4.5, $+$6.6]}
\pndef{e13d/cifar100-10t-cil/er/shared_reinit/adamw0.05-vs-sgd1e-4/cilwa/diff}{$+$5.6}
\pndef{e13d/cifar100-10t-cil/er/shared_reinit/adamw0.05-vs-sgd1e-4/cilwa/hw}{1.0}
\pndef{e13d/cifar100-10t-cil/er/shared_reinit/adamw0.05-vs-sgd1e-4/cilwa/n}{10}
\pndef{e13d/cifar100-10t-cil/er/shared_reinit/adamw0.05-vs-sgd1e-4/cilwa/p}{$<$0.001}
\pndef{e13d/cifar100-10t-cil/er/shared_reinit/adamw0.05-vs-sgd1e-4/cilwa/wins}{10/10}
\pndef{e13d/cifar100-10t-cil/er/shared_reinit/adamw0.05-vs-sgd1e-4/probe/ci}{[$+$4.1, $+$5.0]}
\pndef{e13d/cifar100-10t-cil/er/shared_reinit/adamw0.05-vs-sgd1e-4/probe/diff}{$+$4.6}
\pndef{e13d/cifar100-10t-cil/er/shared_reinit/adamw0.05-vs-sgd1e-4/probe/hw}{0.4}
\pndef{e13d/cifar100-10t-cil/er/shared_reinit/adamw0.05-vs-sgd1e-4/probe/n}{10}
\pndef{e13d/cifar100-10t-cil/er/shared_reinit/adamw0.05-vs-sgd1e-4/probe/p}{$<$0.001}
\pndef{e13d/cifar100-10t-cil/er/shared_reinit/adamw0.05-vs-sgd1e-4/probe/wins}{10/10}
\pndef{e13d/cifar100-10t/der/shared/adaml21e-4-vs-adam0/acc/ci}{[$-$5.7, $-$3.6]}
\pndef{e13d/cifar100-10t/der/shared/adaml21e-4-vs-adam0/acc/diff}{$-$4.7}
\pndef{e13d/cifar100-10t/der/shared/adaml21e-4-vs-adam0/acc/hw}{1.1}
\pndef{e13d/cifar100-10t/der/shared/adaml21e-4-vs-adam0/acc/n}{5}
\pndef{e13d/cifar100-10t/der/shared/adaml21e-4-vs-adam0/acc/p}{$<$0.001}
\pndef{e13d/cifar100-10t/der/shared/adaml21e-4-vs-adam0/acc/wins}{0/5}
\pndef{e13d/cifar100-10t/der/shared/adaml21e-4-vs-adam0/probe/ci}{[$-$3.6, $-$1.1]}
\pndef{e13d/cifar100-10t/der/shared/adaml21e-4-vs-adam0/probe/diff}{$-$2.4}
\pndef{e13d/cifar100-10t/der/shared/adaml21e-4-vs-adam0/probe/hw}{1.3}
\pndef{e13d/cifar100-10t/der/shared/adaml21e-4-vs-adam0/probe/n}{5}
\pndef{e13d/cifar100-10t/der/shared/adaml21e-4-vs-adam0/probe/p}{0.007}
\pndef{e13d/cifar100-10t/der/shared/adaml21e-4-vs-adam0/probe/wins}{0/5}
\pndef{e13d/cifar100-10t/der/shared/adaml21e-4-vs-adaml25e-4/acc/ci}{[$+$4.0, $+$7.0]}
\pndef{e13d/cifar100-10t/der/shared/adaml21e-4-vs-adaml25e-4/acc/diff}{$+$5.5}
\pndef{e13d/cifar100-10t/der/shared/adaml21e-4-vs-adaml25e-4/acc/hw}{1.5}
\pndef{e13d/cifar100-10t/der/shared/adaml21e-4-vs-adaml25e-4/acc/n}{5}
\pndef{e13d/cifar100-10t/der/shared/adaml21e-4-vs-adaml25e-4/acc/p}{$<$0.001}
\pndef{e13d/cifar100-10t/der/shared/adaml21e-4-vs-adaml25e-4/acc/wins}{5/5}
\pndef{e13d/cifar100-10t/der/shared/adaml21e-4-vs-adaml25e-4/probe/ci}{[$+$2.3, $+$4.5]}
\pndef{e13d/cifar100-10t/der/shared/adaml21e-4-vs-adaml25e-4/probe/diff}{$+$3.4}
\pndef{e13d/cifar100-10t/der/shared/adaml21e-4-vs-adaml25e-4/probe/hw}{1.1}
\pndef{e13d/cifar100-10t/der/shared/adaml21e-4-vs-adaml25e-4/probe/n}{5}
\pndef{e13d/cifar100-10t/der/shared/adaml21e-4-vs-adaml25e-4/probe/p}{$<$0.001}
\pndef{e13d/cifar100-10t/der/shared/adaml21e-4-vs-adaml25e-4/probe/wins}{5/5}
\pndef{e13d/cifar100-10t/der/shared/adaml21e-4-vs-adamw0.05/acc/ci}{[$-$5.3, $-$3.3]}
\pndef{e13d/cifar100-10t/der/shared/adaml21e-4-vs-adamw0.05/acc/diff}{$-$4.3}
\pndef{e13d/cifar100-10t/der/shared/adaml21e-4-vs-adamw0.05/acc/hw}{1.0}
\pndef{e13d/cifar100-10t/der/shared/adaml21e-4-vs-adamw0.05/acc/n}{5}
\pndef{e13d/cifar100-10t/der/shared/adaml21e-4-vs-adamw0.05/acc/p}{$<$0.001}
\pndef{e13d/cifar100-10t/der/shared/adaml21e-4-vs-adamw0.05/acc/wins}{0/5}
\pndef{e13d/cifar100-10t/der/shared/adaml21e-4-vs-adamw0.05/probe/ci}{[$-$2.3, $-$1.5]}
\pndef{e13d/cifar100-10t/der/shared/adaml21e-4-vs-adamw0.05/probe/diff}{$-$1.9}
\pndef{e13d/cifar100-10t/der/shared/adaml21e-4-vs-adamw0.05/probe/hw}{0.4}
\pndef{e13d/cifar100-10t/der/shared/adaml21e-4-vs-adamw0.05/probe/n}{5}
\pndef{e13d/cifar100-10t/der/shared/adaml21e-4-vs-adamw0.05/probe/p}{$<$0.001}
\pndef{e13d/cifar100-10t/der/shared/adaml21e-4-vs-adamw0.05/probe/wins}{0/5}
\pndef{e13d/cifar100-10t/der/shared/adaml21e-4-vs-sgd1e-4/acc/ci}{[$-$3.1, $+$0.2]}
\pndef{e13d/cifar100-10t/der/shared/adaml21e-4-vs-sgd1e-4/acc/diff}{$-$1.4}
\pndef{e13d/cifar100-10t/der/shared/adaml21e-4-vs-sgd1e-4/acc/hw}{1.6}
\pndef{e13d/cifar100-10t/der/shared/adaml21e-4-vs-sgd1e-4/acc/n}{5}
\pndef{e13d/cifar100-10t/der/shared/adaml21e-4-vs-sgd1e-4/acc/p}{0.072}
\pndef{e13d/cifar100-10t/der/shared/adaml21e-4-vs-sgd1e-4/acc/wins}{1/5}
\pndef{e13d/cifar100-10t/der/shared/adaml21e-4-vs-sgd1e-4/probe/ci}{[$+$2.5, $+$4.1]}
\pndef{e13d/cifar100-10t/der/shared/adaml21e-4-vs-sgd1e-4/probe/diff}{$+$3.3}
\pndef{e13d/cifar100-10t/der/shared/adaml21e-4-vs-sgd1e-4/probe/hw}{0.8}
\pndef{e13d/cifar100-10t/der/shared/adaml21e-4-vs-sgd1e-4/probe/n}{5}
\pndef{e13d/cifar100-10t/der/shared/adaml21e-4-vs-sgd1e-4/probe/p}{$<$0.001}
\pndef{e13d/cifar100-10t/der/shared/adaml21e-4-vs-sgd1e-4/probe/wins}{5/5}
\pndef{e13d/cifar100-10t/der/shared/adaml25e-4-vs-adam0/acc/ci}{[$-$11.1, $-$9.3]}
\pndef{e13d/cifar100-10t/der/shared/adaml25e-4-vs-adam0/acc/diff}{$-$10.2}
\pndef{e13d/cifar100-10t/der/shared/adaml25e-4-vs-adam0/acc/hw}{0.9}
\pndef{e13d/cifar100-10t/der/shared/adaml25e-4-vs-adam0/acc/n}{5}
\pndef{e13d/cifar100-10t/der/shared/adaml25e-4-vs-adam0/acc/p}{$<$0.001}
\pndef{e13d/cifar100-10t/der/shared/adaml25e-4-vs-adam0/acc/wins}{0/5}
\pndef{e13d/cifar100-10t/der/shared/adaml25e-4-vs-adam0/probe/ci}{[$-$6.7, $-$4.7]}
\pndef{e13d/cifar100-10t/der/shared/adaml25e-4-vs-adam0/probe/diff}{$-$5.7}
\pndef{e13d/cifar100-10t/der/shared/adaml25e-4-vs-adam0/probe/hw}{1.0}
\pndef{e13d/cifar100-10t/der/shared/adaml25e-4-vs-adam0/probe/n}{5}
\pndef{e13d/cifar100-10t/der/shared/adaml25e-4-vs-adam0/probe/p}{$<$0.001}
\pndef{e13d/cifar100-10t/der/shared/adaml25e-4-vs-adam0/probe/wins}{0/5}
\pndef{e13d/cifar100-10t/der/shared/adaml25e-4-vs-adaml21e-4/acc/ci}{[$-$7.0, $-$4.0]}
\pndef{e13d/cifar100-10t/der/shared/adaml25e-4-vs-adaml21e-4/acc/diff}{$-$5.5}
\pndef{e13d/cifar100-10t/der/shared/adaml25e-4-vs-adaml21e-4/acc/hw}{1.5}
\pndef{e13d/cifar100-10t/der/shared/adaml25e-4-vs-adaml21e-4/acc/n}{5}
\pndef{e13d/cifar100-10t/der/shared/adaml25e-4-vs-adaml21e-4/acc/p}{$<$0.001}
\pndef{e13d/cifar100-10t/der/shared/adaml25e-4-vs-adaml21e-4/acc/wins}{0/5}
\pndef{e13d/cifar100-10t/der/shared/adaml25e-4-vs-adaml21e-4/probe/ci}{[$-$4.5, $-$2.3]}
\pndef{e13d/cifar100-10t/der/shared/adaml25e-4-vs-adaml21e-4/probe/diff}{$-$3.4}
\pndef{e13d/cifar100-10t/der/shared/adaml25e-4-vs-adaml21e-4/probe/hw}{1.1}
\pndef{e13d/cifar100-10t/der/shared/adaml25e-4-vs-adaml21e-4/probe/n}{5}
\pndef{e13d/cifar100-10t/der/shared/adaml25e-4-vs-adaml21e-4/probe/p}{$<$0.001}
\pndef{e13d/cifar100-10t/der/shared/adaml25e-4-vs-adaml21e-4/probe/wins}{0/5}
\pndef{e13d/cifar100-10t/der/shared/adaml25e-4-vs-adamw0.05/acc/ci}{[$-$11.3, $-$8.4]}
\pndef{e13d/cifar100-10t/der/shared/adaml25e-4-vs-adamw0.05/acc/diff}{$-$9.8}
\pndef{e13d/cifar100-10t/der/shared/adaml25e-4-vs-adamw0.05/acc/hw}{1.5}
\pndef{e13d/cifar100-10t/der/shared/adaml25e-4-vs-adamw0.05/acc/n}{5}
\pndef{e13d/cifar100-10t/der/shared/adaml25e-4-vs-adamw0.05/acc/p}{$<$0.001}
\pndef{e13d/cifar100-10t/der/shared/adaml25e-4-vs-adamw0.05/acc/wins}{0/5}
\pndef{e13d/cifar100-10t/der/shared/adaml25e-4-vs-adamw0.05/probe/ci}{[$-$6.1, $-$4.4]}
\pndef{e13d/cifar100-10t/der/shared/adaml25e-4-vs-adamw0.05/probe/diff}{$-$5.3}
\pndef{e13d/cifar100-10t/der/shared/adaml25e-4-vs-adamw0.05/probe/hw}{0.8}
\pndef{e13d/cifar100-10t/der/shared/adaml25e-4-vs-adamw0.05/probe/n}{5}
\pndef{e13d/cifar100-10t/der/shared/adaml25e-4-vs-adamw0.05/probe/p}{$<$0.001}
\pndef{e13d/cifar100-10t/der/shared/adaml25e-4-vs-adamw0.05/probe/wins}{0/5}
\pndef{e13d/cifar100-10t/der/shared/adaml25e-4-vs-sgd1e-4/acc/ci}{[$-$8.7, $-$5.2]}
\pndef{e13d/cifar100-10t/der/shared/adaml25e-4-vs-sgd1e-4/acc/diff}{$-$6.9}
\pndef{e13d/cifar100-10t/der/shared/adaml25e-4-vs-sgd1e-4/acc/hw}{1.8}
\pndef{e13d/cifar100-10t/der/shared/adaml25e-4-vs-sgd1e-4/acc/n}{5}
\pndef{e13d/cifar100-10t/der/shared/adaml25e-4-vs-sgd1e-4/acc/p}{$<$0.001}
\pndef{e13d/cifar100-10t/der/shared/adaml25e-4-vs-sgd1e-4/acc/wins}{0/5}
\pndef{e13d/cifar100-10t/der/shared/adaml25e-4-vs-sgd1e-4/probe/ci}{[$-$1.3, $+$1.2]}
\pndef{e13d/cifar100-10t/der/shared/adaml25e-4-vs-sgd1e-4/probe/diff}{$-$0.1}
\pndef{e13d/cifar100-10t/der/shared/adaml25e-4-vs-sgd1e-4/probe/hw}{1.2}
\pndef{e13d/cifar100-10t/der/shared/adaml25e-4-vs-sgd1e-4/probe/n}{5}
\pndef{e13d/cifar100-10t/der/shared/adaml25e-4-vs-sgd1e-4/probe/p}{0.885}
\pndef{e13d/cifar100-10t/der/shared/adaml25e-4-vs-sgd1e-4/probe/wins}{3/5}
\pndef{e13d/cifar100-10t/der/shared/adamw0.05-vs-adam0/acc/ci}{[$-$1.0, $+$0.3]}
\pndef{e13d/cifar100-10t/der/shared/adamw0.05-vs-adam0/acc/diff}{$-$0.3}
\pndef{e13d/cifar100-10t/der/shared/adamw0.05-vs-adam0/acc/hw}{0.7}
\pndef{e13d/cifar100-10t/der/shared/adamw0.05-vs-adam0/acc/n}{5}
\pndef{e13d/cifar100-10t/der/shared/adamw0.05-vs-adam0/acc/p}{0.227}
\pndef{e13d/cifar100-10t/der/shared/adamw0.05-vs-adam0/acc/wins}{1/5}
\pndef{e13d/cifar100-10t/der/shared/adamw0.05-vs-adam0/probe/ci}{[$-$1.7, $+$0.8]}
\pndef{e13d/cifar100-10t/der/shared/adamw0.05-vs-adam0/probe/diff}{$-$0.5}
\pndef{e13d/cifar100-10t/der/shared/adamw0.05-vs-adam0/probe/hw}{1.3}
\pndef{e13d/cifar100-10t/der/shared/adamw0.05-vs-adam0/probe/n}{5}
\pndef{e13d/cifar100-10t/der/shared/adamw0.05-vs-adam0/probe/p}{0.375}
\pndef{e13d/cifar100-10t/der/shared/adamw0.05-vs-adam0/probe/wins}{1/5}
\pndef{e13d/cifar100-10t/der/shared/adamw0.05-vs-adaml21e-4/acc/ci}{[$+$3.3, $+$5.3]}
\pndef{e13d/cifar100-10t/der/shared/adamw0.05-vs-adaml21e-4/acc/diff}{$+$4.3}
\pndef{e13d/cifar100-10t/der/shared/adamw0.05-vs-adaml21e-4/acc/hw}{1.0}
\pndef{e13d/cifar100-10t/der/shared/adamw0.05-vs-adaml21e-4/acc/n}{5}
\pndef{e13d/cifar100-10t/der/shared/adamw0.05-vs-adaml21e-4/acc/p}{$<$0.001}
\pndef{e13d/cifar100-10t/der/shared/adamw0.05-vs-adaml21e-4/acc/wins}{5/5}
\pndef{e13d/cifar100-10t/der/shared/adamw0.05-vs-adaml21e-4/probe/ci}{[$+$1.5, $+$2.3]}
\pndef{e13d/cifar100-10t/der/shared/adamw0.05-vs-adaml21e-4/probe/diff}{$+$1.9}
\pndef{e13d/cifar100-10t/der/shared/adamw0.05-vs-adaml21e-4/probe/hw}{0.4}
\pndef{e13d/cifar100-10t/der/shared/adamw0.05-vs-adaml21e-4/probe/n}{5}
\pndef{e13d/cifar100-10t/der/shared/adamw0.05-vs-adaml21e-4/probe/p}{$<$0.001}
\pndef{e13d/cifar100-10t/der/shared/adamw0.05-vs-adaml21e-4/probe/wins}{5/5}
\pndef{e13d/cifar100-10t/der/shared/adamw0.05-vs-adaml25e-4/acc/ci}{[$+$8.4, $+$11.3]}
\pndef{e13d/cifar100-10t/der/shared/adamw0.05-vs-adaml25e-4/acc/diff}{$+$9.8}
\pndef{e13d/cifar100-10t/der/shared/adamw0.05-vs-adaml25e-4/acc/hw}{1.5}
\pndef{e13d/cifar100-10t/der/shared/adamw0.05-vs-adaml25e-4/acc/n}{5}
\pndef{e13d/cifar100-10t/der/shared/adamw0.05-vs-adaml25e-4/acc/p}{$<$0.001}
\pndef{e13d/cifar100-10t/der/shared/adamw0.05-vs-adaml25e-4/acc/wins}{5/5}
\pndef{e13d/cifar100-10t/der/shared/adamw0.05-vs-adaml25e-4/probe/ci}{[$+$4.4, $+$6.1]}
\pndef{e13d/cifar100-10t/der/shared/adamw0.05-vs-adaml25e-4/probe/diff}{$+$5.3}
\pndef{e13d/cifar100-10t/der/shared/adamw0.05-vs-adaml25e-4/probe/hw}{0.8}
\pndef{e13d/cifar100-10t/der/shared/adamw0.05-vs-adaml25e-4/probe/n}{5}
\pndef{e13d/cifar100-10t/der/shared/adamw0.05-vs-adaml25e-4/probe/p}{$<$0.001}
\pndef{e13d/cifar100-10t/der/shared/adamw0.05-vs-adaml25e-4/probe/wins}{5/5}
\pndef{e13d/cifar100-10t/der/shared/adamw0.05-vs-sgd1e-4/acc/ci}{[$+$2.2, $+$3.6]}
\pndef{e13d/cifar100-10t/der/shared/adamw0.05-vs-sgd1e-4/acc/diff}{$+$2.9}
\pndef{e13d/cifar100-10t/der/shared/adamw0.05-vs-sgd1e-4/acc/hw}{0.7}
\pndef{e13d/cifar100-10t/der/shared/adamw0.05-vs-sgd1e-4/acc/n}{5}
\pndef{e13d/cifar100-10t/der/shared/adamw0.05-vs-sgd1e-4/acc/p}{$<$0.001}
\pndef{e13d/cifar100-10t/der/shared/adamw0.05-vs-sgd1e-4/acc/wins}{5/5}
\pndef{e13d/cifar100-10t/der/shared/adamw0.05-vs-sgd1e-4/probe/ci}{[$+$4.5, $+$5.9]}
\pndef{e13d/cifar100-10t/der/shared/adamw0.05-vs-sgd1e-4/probe/diff}{$+$5.2}
\pndef{e13d/cifar100-10t/der/shared/adamw0.05-vs-sgd1e-4/probe/hw}{0.7}
\pndef{e13d/cifar100-10t/der/shared/adamw0.05-vs-sgd1e-4/probe/n}{5}
\pndef{e13d/cifar100-10t/der/shared/adamw0.05-vs-sgd1e-4/probe/p}{$<$0.001}
\pndef{e13d/cifar100-10t/der/shared/adamw0.05-vs-sgd1e-4/probe/wins}{5/5}
\pndef{e13d/cifar100-10t/er/shared/adaml21e-4-vs-adam0/acc/ci}{[$-$5.8, $-$2.5]}
\pndef{e13d/cifar100-10t/er/shared/adaml21e-4-vs-adam0/acc/diff}{$-$4.1}
\pndef{e13d/cifar100-10t/er/shared/adaml21e-4-vs-adam0/acc/hw}{1.7}
\pndef{e13d/cifar100-10t/er/shared/adaml21e-4-vs-adam0/acc/n}{5}
\pndef{e13d/cifar100-10t/er/shared/adaml21e-4-vs-adam0/acc/p}{0.002}
\pndef{e13d/cifar100-10t/er/shared/adaml21e-4-vs-adam0/acc/wins}{0/5}
\pndef{e13d/cifar100-10t/er/shared/adaml21e-4-vs-adam0/probe/ci}{[$-$3.2, $-$0.9]}
\pndef{e13d/cifar100-10t/er/shared/adaml21e-4-vs-adam0/probe/diff}{$-$2.0}
\pndef{e13d/cifar100-10t/er/shared/adaml21e-4-vs-adam0/probe/hw}{1.2}
\pndef{e13d/cifar100-10t/er/shared/adaml21e-4-vs-adam0/probe/n}{5}
\pndef{e13d/cifar100-10t/er/shared/adaml21e-4-vs-adam0/probe/p}{0.008}
\pndef{e13d/cifar100-10t/er/shared/adaml21e-4-vs-adam0/probe/wins}{0/5}
\pndef{e13d/cifar100-10t/er/shared/adaml21e-4-vs-adaml25e-4/acc/ci}{[$+$7.7, $+$10.7]}
\pndef{e13d/cifar100-10t/er/shared/adaml21e-4-vs-adaml25e-4/acc/diff}{$+$9.2}
\pndef{e13d/cifar100-10t/er/shared/adaml21e-4-vs-adaml25e-4/acc/hw}{1.5}
\pndef{e13d/cifar100-10t/er/shared/adaml21e-4-vs-adaml25e-4/acc/n}{5}
\pndef{e13d/cifar100-10t/er/shared/adaml21e-4-vs-adaml25e-4/acc/p}{$<$0.001}
\pndef{e13d/cifar100-10t/er/shared/adaml21e-4-vs-adaml25e-4/acc/wins}{5/5}
\pndef{e13d/cifar100-10t/er/shared/adaml21e-4-vs-adaml25e-4/probe/ci}{[$+$3.6, $+$7.1]}
\pndef{e13d/cifar100-10t/er/shared/adaml21e-4-vs-adaml25e-4/probe/diff}{$+$5.4}
\pndef{e13d/cifar100-10t/er/shared/adaml21e-4-vs-adaml25e-4/probe/hw}{1.8}
\pndef{e13d/cifar100-10t/er/shared/adaml21e-4-vs-adaml25e-4/probe/n}{5}
\pndef{e13d/cifar100-10t/er/shared/adaml21e-4-vs-adaml25e-4/probe/p}{0.001}
\pndef{e13d/cifar100-10t/er/shared/adaml21e-4-vs-adaml25e-4/probe/wins}{5/5}
\pndef{e13d/cifar100-10t/er/shared/adaml21e-4-vs-adamw0.05/acc/ci}{[$-$6.1, $-$3.6]}
\pndef{e13d/cifar100-10t/er/shared/adaml21e-4-vs-adamw0.05/acc/diff}{$-$4.8}
\pndef{e13d/cifar100-10t/er/shared/adaml21e-4-vs-adamw0.05/acc/hw}{1.2}
\pndef{e13d/cifar100-10t/er/shared/adaml21e-4-vs-adamw0.05/acc/n}{5}
\pndef{e13d/cifar100-10t/er/shared/adaml21e-4-vs-adamw0.05/acc/p}{$<$0.001}
\pndef{e13d/cifar100-10t/er/shared/adaml21e-4-vs-adamw0.05/acc/wins}{0/5}
\pndef{e13d/cifar100-10t/er/shared/adaml21e-4-vs-adamw0.05/probe/ci}{[$-$3.4, $-$1.6]}
\pndef{e13d/cifar100-10t/er/shared/adaml21e-4-vs-adamw0.05/probe/diff}{$-$2.5}
\pndef{e13d/cifar100-10t/er/shared/adaml21e-4-vs-adamw0.05/probe/hw}{0.9}
\pndef{e13d/cifar100-10t/er/shared/adaml21e-4-vs-adamw0.05/probe/n}{5}
\pndef{e13d/cifar100-10t/er/shared/adaml21e-4-vs-adamw0.05/probe/p}{0.002}
\pndef{e13d/cifar100-10t/er/shared/adaml21e-4-vs-adamw0.05/probe/wins}{0/5}
\pndef{e13d/cifar100-10t/er/shared/adaml21e-4-vs-sgd1e-4/acc/ci}{[$-$5.0, $-$2.2]}
\pndef{e13d/cifar100-10t/er/shared/adaml21e-4-vs-sgd1e-4/acc/diff}{$-$3.6}
\pndef{e13d/cifar100-10t/er/shared/adaml21e-4-vs-sgd1e-4/acc/hw}{1.4}
\pndef{e13d/cifar100-10t/er/shared/adaml21e-4-vs-sgd1e-4/acc/n}{5}
\pndef{e13d/cifar100-10t/er/shared/adaml21e-4-vs-sgd1e-4/acc/p}{0.002}
\pndef{e13d/cifar100-10t/er/shared/adaml21e-4-vs-sgd1e-4/acc/wins}{0/5}
\pndef{e13d/cifar100-10t/er/shared/adaml21e-4-vs-sgd1e-4/probe/ci}{[$+$0.2, $+$1.7]}
\pndef{e13d/cifar100-10t/er/shared/adaml21e-4-vs-sgd1e-4/probe/diff}{$+$1.0}
\pndef{e13d/cifar100-10t/er/shared/adaml21e-4-vs-sgd1e-4/probe/hw}{0.8}
\pndef{e13d/cifar100-10t/er/shared/adaml21e-4-vs-sgd1e-4/probe/n}{5}
\pndef{e13d/cifar100-10t/er/shared/adaml21e-4-vs-sgd1e-4/probe/p}{0.028}
\pndef{e13d/cifar100-10t/er/shared/adaml21e-4-vs-sgd1e-4/probe/wins}{5/5}
\pndef{e13d/cifar100-10t/er/shared/adaml25e-4-vs-adam0/acc/ci}{[$-$15.6, $-$11.1]}
\pndef{e13d/cifar100-10t/er/shared/adaml25e-4-vs-adam0/acc/diff}{$-$13.3}
\pndef{e13d/cifar100-10t/er/shared/adaml25e-4-vs-adam0/acc/hw}{2.2}
\pndef{e13d/cifar100-10t/er/shared/adaml25e-4-vs-adam0/acc/n}{5}
\pndef{e13d/cifar100-10t/er/shared/adaml25e-4-vs-adam0/acc/p}{$<$0.001}
\pndef{e13d/cifar100-10t/er/shared/adaml25e-4-vs-adam0/acc/wins}{0/5}
\pndef{e13d/cifar100-10t/er/shared/adaml25e-4-vs-adam0/probe/ci}{[$-$9.3, $-$5.4]}
\pndef{e13d/cifar100-10t/er/shared/adaml25e-4-vs-adam0/probe/diff}{$-$7.4}
\pndef{e13d/cifar100-10t/er/shared/adaml25e-4-vs-adam0/probe/hw}{2.0}
\pndef{e13d/cifar100-10t/er/shared/adaml25e-4-vs-adam0/probe/n}{5}
\pndef{e13d/cifar100-10t/er/shared/adaml25e-4-vs-adam0/probe/p}{$<$0.001}
\pndef{e13d/cifar100-10t/er/shared/adaml25e-4-vs-adam0/probe/wins}{0/5}
\pndef{e13d/cifar100-10t/er/shared/adaml25e-4-vs-adaml21e-4/acc/ci}{[$-$10.7, $-$7.7]}
\pndef{e13d/cifar100-10t/er/shared/adaml25e-4-vs-adaml21e-4/acc/diff}{$-$9.2}
\pndef{e13d/cifar100-10t/er/shared/adaml25e-4-vs-adaml21e-4/acc/hw}{1.5}
\pndef{e13d/cifar100-10t/er/shared/adaml25e-4-vs-adaml21e-4/acc/n}{5}
\pndef{e13d/cifar100-10t/er/shared/adaml25e-4-vs-adaml21e-4/acc/p}{$<$0.001}
\pndef{e13d/cifar100-10t/er/shared/adaml25e-4-vs-adaml21e-4/acc/wins}{0/5}
\pndef{e13d/cifar100-10t/er/shared/adaml25e-4-vs-adaml21e-4/probe/ci}{[$-$7.1, $-$3.6]}
\pndef{e13d/cifar100-10t/er/shared/adaml25e-4-vs-adaml21e-4/probe/diff}{$-$5.4}
\pndef{e13d/cifar100-10t/er/shared/adaml25e-4-vs-adaml21e-4/probe/hw}{1.8}
\pndef{e13d/cifar100-10t/er/shared/adaml25e-4-vs-adaml21e-4/probe/n}{5}
\pndef{e13d/cifar100-10t/er/shared/adaml25e-4-vs-adaml21e-4/probe/p}{0.001}
\pndef{e13d/cifar100-10t/er/shared/adaml25e-4-vs-adaml21e-4/probe/wins}{0/5}
\pndef{e13d/cifar100-10t/er/shared/adaml25e-4-vs-adamw0.05/acc/ci}{[$-$16.0, $-$12.1]}
\pndef{e13d/cifar100-10t/er/shared/adaml25e-4-vs-adamw0.05/acc/diff}{$-$14.0}
\pndef{e13d/cifar100-10t/er/shared/adaml25e-4-vs-adamw0.05/acc/hw}{1.9}
\pndef{e13d/cifar100-10t/er/shared/adaml25e-4-vs-adamw0.05/acc/n}{5}
\pndef{e13d/cifar100-10t/er/shared/adaml25e-4-vs-adamw0.05/acc/p}{$<$0.001}
\pndef{e13d/cifar100-10t/er/shared/adaml25e-4-vs-adamw0.05/acc/wins}{0/5}
\pndef{e13d/cifar100-10t/er/shared/adaml25e-4-vs-adamw0.05/probe/ci}{[$-$9.3, $-$6.4]}
\pndef{e13d/cifar100-10t/er/shared/adaml25e-4-vs-adamw0.05/probe/diff}{$-$7.8}
\pndef{e13d/cifar100-10t/er/shared/adaml25e-4-vs-adamw0.05/probe/hw}{1.5}
\pndef{e13d/cifar100-10t/er/shared/adaml25e-4-vs-adamw0.05/probe/n}{5}
\pndef{e13d/cifar100-10t/er/shared/adaml25e-4-vs-adamw0.05/probe/p}{$<$0.001}
\pndef{e13d/cifar100-10t/er/shared/adaml25e-4-vs-adamw0.05/probe/wins}{0/5}
\pndef{e13d/cifar100-10t/er/shared/adaml25e-4-vs-sgd1e-4/acc/ci}{[$-$15.0, $-$10.6]}
\pndef{e13d/cifar100-10t/er/shared/adaml25e-4-vs-sgd1e-4/acc/diff}{$-$12.8}
\pndef{e13d/cifar100-10t/er/shared/adaml25e-4-vs-sgd1e-4/acc/hw}{2.2}
\pndef{e13d/cifar100-10t/er/shared/adaml25e-4-vs-sgd1e-4/acc/n}{5}
\pndef{e13d/cifar100-10t/er/shared/adaml25e-4-vs-sgd1e-4/acc/p}{$<$0.001}
\pndef{e13d/cifar100-10t/er/shared/adaml25e-4-vs-sgd1e-4/acc/wins}{0/5}
\pndef{e13d/cifar100-10t/er/shared/adaml25e-4-vs-sgd1e-4/probe/ci}{[$-$6.2, $-$2.6]}
\pndef{e13d/cifar100-10t/er/shared/adaml25e-4-vs-sgd1e-4/probe/diff}{$-$4.4}
\pndef{e13d/cifar100-10t/er/shared/adaml25e-4-vs-sgd1e-4/probe/hw}{1.8}
\pndef{e13d/cifar100-10t/er/shared/adaml25e-4-vs-sgd1e-4/probe/n}{5}
\pndef{e13d/cifar100-10t/er/shared/adaml25e-4-vs-sgd1e-4/probe/p}{0.003}
\pndef{e13d/cifar100-10t/er/shared/adaml25e-4-vs-sgd1e-4/probe/wins}{0/5}
\pndef{e13d/cifar100-10t/er/shared/adamw0.05-vs-adam0/acc/ci}{[$-$0.5, $+$1.9]}
\pndef{e13d/cifar100-10t/er/shared/adamw0.05-vs-adam0/acc/diff}{$+$0.7}
\pndef{e13d/cifar100-10t/er/shared/adamw0.05-vs-adam0/acc/hw}{1.2}
\pndef{e13d/cifar100-10t/er/shared/adamw0.05-vs-adam0/acc/n}{5}
\pndef{e13d/cifar100-10t/er/shared/adamw0.05-vs-adam0/acc/p}{0.171}
\pndef{e13d/cifar100-10t/er/shared/adamw0.05-vs-adam0/acc/wins}{4/5}
\pndef{e13d/cifar100-10t/er/shared/adamw0.05-vs-adam0/probe/ci}{[$-$0.6, $+$1.4]}
\pndef{e13d/cifar100-10t/er/shared/adamw0.05-vs-adam0/probe/diff}{$+$0.4}
\pndef{e13d/cifar100-10t/er/shared/adamw0.05-vs-adam0/probe/hw}{1.0}
\pndef{e13d/cifar100-10t/er/shared/adamw0.05-vs-adam0/probe/n}{5}
\pndef{e13d/cifar100-10t/er/shared/adamw0.05-vs-adam0/probe/p}{0.289}
\pndef{e13d/cifar100-10t/er/shared/adamw0.05-vs-adam0/probe/wins}{4/5}
\pndef{e13d/cifar100-10t/er/shared/adamw0.05-vs-adaml21e-4/acc/ci}{[$+$3.6, $+$6.1]}
\pndef{e13d/cifar100-10t/er/shared/adamw0.05-vs-adaml21e-4/acc/diff}{$+$4.8}
\pndef{e13d/cifar100-10t/er/shared/adamw0.05-vs-adaml21e-4/acc/hw}{1.2}
\pndef{e13d/cifar100-10t/er/shared/adamw0.05-vs-adaml21e-4/acc/n}{5}
\pndef{e13d/cifar100-10t/er/shared/adamw0.05-vs-adaml21e-4/acc/p}{$<$0.001}
\pndef{e13d/cifar100-10t/er/shared/adamw0.05-vs-adaml21e-4/acc/wins}{5/5}
\pndef{e13d/cifar100-10t/er/shared/adamw0.05-vs-adaml21e-4/probe/ci}{[$+$1.6, $+$3.4]}
\pndef{e13d/cifar100-10t/er/shared/adamw0.05-vs-adaml21e-4/probe/diff}{$+$2.5}
\pndef{e13d/cifar100-10t/er/shared/adamw0.05-vs-adaml21e-4/probe/hw}{0.9}
\pndef{e13d/cifar100-10t/er/shared/adamw0.05-vs-adaml21e-4/probe/n}{5}
\pndef{e13d/cifar100-10t/er/shared/adamw0.05-vs-adaml21e-4/probe/p}{0.002}
\pndef{e13d/cifar100-10t/er/shared/adamw0.05-vs-adaml21e-4/probe/wins}{5/5}
\pndef{e13d/cifar100-10t/er/shared/adamw0.05-vs-adaml25e-4/acc/ci}{[$+$12.1, $+$16.0]}
\pndef{e13d/cifar100-10t/er/shared/adamw0.05-vs-adaml25e-4/acc/diff}{$+$14.0}
\pndef{e13d/cifar100-10t/er/shared/adamw0.05-vs-adaml25e-4/acc/hw}{1.9}
\pndef{e13d/cifar100-10t/er/shared/adamw0.05-vs-adaml25e-4/acc/n}{5}
\pndef{e13d/cifar100-10t/er/shared/adamw0.05-vs-adaml25e-4/acc/p}{$<$0.001}
\pndef{e13d/cifar100-10t/er/shared/adamw0.05-vs-adaml25e-4/acc/wins}{5/5}
\pndef{e13d/cifar100-10t/er/shared/adamw0.05-vs-adaml25e-4/probe/ci}{[$+$6.4, $+$9.3]}
\pndef{e13d/cifar100-10t/er/shared/adamw0.05-vs-adaml25e-4/probe/diff}{$+$7.8}
\pndef{e13d/cifar100-10t/er/shared/adamw0.05-vs-adaml25e-4/probe/hw}{1.5}
\pndef{e13d/cifar100-10t/er/shared/adamw0.05-vs-adaml25e-4/probe/n}{5}
\pndef{e13d/cifar100-10t/er/shared/adamw0.05-vs-adaml25e-4/probe/p}{$<$0.001}
\pndef{e13d/cifar100-10t/er/shared/adamw0.05-vs-adaml25e-4/probe/wins}{5/5}
\pndef{e13d/cifar100-10t/er/shared/adamw0.05-vs-sgd1e-4/acc/ci}{[$+$0.7, $+$1.7]}
\pndef{e13d/cifar100-10t/er/shared/adamw0.05-vs-sgd1e-4/acc/diff}{$+$1.2}
\pndef{e13d/cifar100-10t/er/shared/adamw0.05-vs-sgd1e-4/acc/hw}{0.5}
\pndef{e13d/cifar100-10t/er/shared/adamw0.05-vs-sgd1e-4/acc/n}{5}
\pndef{e13d/cifar100-10t/er/shared/adamw0.05-vs-sgd1e-4/acc/p}{0.002}
\pndef{e13d/cifar100-10t/er/shared/adamw0.05-vs-sgd1e-4/acc/wins}{5/5}
\pndef{e13d/cifar100-10t/er/shared/adamw0.05-vs-sgd1e-4/probe/ci}{[$+$3.0, $+$3.9]}
\pndef{e13d/cifar100-10t/er/shared/adamw0.05-vs-sgd1e-4/probe/diff}{$+$3.4}
\pndef{e13d/cifar100-10t/er/shared/adamw0.05-vs-sgd1e-4/probe/hw}{0.5}
\pndef{e13d/cifar100-10t/er/shared/adamw0.05-vs-sgd1e-4/probe/n}{5}
\pndef{e13d/cifar100-10t/er/shared/adamw0.05-vs-sgd1e-4/probe/p}{$<$0.001}
\pndef{e13d/cifar100-10t/er/shared/adamw0.05-vs-sgd1e-4/probe/wins}{5/5}
\pndef{e13d/cifar100-10t/ewcl100/shared/adaml21e-4-vs-adam0/acc/ci}{[$-$9.9, $-$2.6]}
\pndef{e13d/cifar100-10t/ewcl100/shared/adaml21e-4-vs-adam0/acc/diff}{$-$6.3}
\pndef{e13d/cifar100-10t/ewcl100/shared/adaml21e-4-vs-adam0/acc/hw}{3.6}
\pndef{e13d/cifar100-10t/ewcl100/shared/adaml21e-4-vs-adam0/acc/n}{5}
\pndef{e13d/cifar100-10t/ewcl100/shared/adaml21e-4-vs-adam0/acc/p}{0.009}
\pndef{e13d/cifar100-10t/ewcl100/shared/adaml21e-4-vs-adam0/acc/wins}{0/5}
\pndef{e13d/cifar100-10t/ewcl100/shared/adaml21e-4-vs-adam0/probe/ci}{[$-$0.5, $+$0.8]}
\pndef{e13d/cifar100-10t/ewcl100/shared/adaml21e-4-vs-adam0/probe/diff}{$+$0.1}
\pndef{e13d/cifar100-10t/ewcl100/shared/adaml21e-4-vs-adam0/probe/hw}{0.7}
\pndef{e13d/cifar100-10t/ewcl100/shared/adaml21e-4-vs-adam0/probe/n}{5}
\pndef{e13d/cifar100-10t/ewcl100/shared/adaml21e-4-vs-adam0/probe/p}{0.612}
\pndef{e13d/cifar100-10t/ewcl100/shared/adaml21e-4-vs-adam0/probe/wins}{2/5}
\pndef{e13d/cifar100-10t/ewcl100/shared/adaml21e-4-vs-adaml25e-4/acc/ci}{[$-$1.1, $+$1.0]}
\pndef{e13d/cifar100-10t/ewcl100/shared/adaml21e-4-vs-adaml25e-4/acc/diff}{0.0}
\pndef{e13d/cifar100-10t/ewcl100/shared/adaml21e-4-vs-adaml25e-4/acc/hw}{1.0}
\pndef{e13d/cifar100-10t/ewcl100/shared/adaml21e-4-vs-adaml25e-4/acc/n}{5}
\pndef{e13d/cifar100-10t/ewcl100/shared/adaml21e-4-vs-adaml25e-4/acc/p}{0.910}
\pndef{e13d/cifar100-10t/ewcl100/shared/adaml21e-4-vs-adaml25e-4/acc/wins}{2/5}
\pndef{e13d/cifar100-10t/ewcl100/shared/adaml21e-4-vs-adaml25e-4/probe/ci}{[$-$0.1, $+$0.7]}
\pndef{e13d/cifar100-10t/ewcl100/shared/adaml21e-4-vs-adaml25e-4/probe/diff}{$+$0.3}
\pndef{e13d/cifar100-10t/ewcl100/shared/adaml21e-4-vs-adaml25e-4/probe/hw}{0.4}
\pndef{e13d/cifar100-10t/ewcl100/shared/adaml21e-4-vs-adaml25e-4/probe/n}{5}
\pndef{e13d/cifar100-10t/ewcl100/shared/adaml21e-4-vs-adaml25e-4/probe/p}{0.138}
\pndef{e13d/cifar100-10t/ewcl100/shared/adaml21e-4-vs-adaml25e-4/probe/wins}{3/5}
\pndef{e13d/cifar100-10t/ewcl100/shared/adaml21e-4-vs-adamw0.05/acc/ci}{[$-$10.0, $-$3.3]}
\pndef{e13d/cifar100-10t/ewcl100/shared/adaml21e-4-vs-adamw0.05/acc/diff}{$-$6.7}
\pndef{e13d/cifar100-10t/ewcl100/shared/adaml21e-4-vs-adamw0.05/acc/hw}{3.3}
\pndef{e13d/cifar100-10t/ewcl100/shared/adaml21e-4-vs-adamw0.05/acc/n}{5}
\pndef{e13d/cifar100-10t/ewcl100/shared/adaml21e-4-vs-adamw0.05/acc/p}{0.005}
\pndef{e13d/cifar100-10t/ewcl100/shared/adaml21e-4-vs-adamw0.05/acc/wins}{0/5}
\pndef{e13d/cifar100-10t/ewcl100/shared/adaml21e-4-vs-adamw0.05/probe/ci}{[$-$1.1, $+$0.2]}
\pndef{e13d/cifar100-10t/ewcl100/shared/adaml21e-4-vs-adamw0.05/probe/diff}{$-$0.5}
\pndef{e13d/cifar100-10t/ewcl100/shared/adaml21e-4-vs-adamw0.05/probe/hw}{0.7}
\pndef{e13d/cifar100-10t/ewcl100/shared/adaml21e-4-vs-adamw0.05/probe/n}{5}
\pndef{e13d/cifar100-10t/ewcl100/shared/adaml21e-4-vs-adamw0.05/probe/p}{0.113}
\pndef{e13d/cifar100-10t/ewcl100/shared/adaml21e-4-vs-adamw0.05/probe/wins}{1/5}
\pndef{e13d/cifar100-10t/ewcl100/shared/adaml21e-4-vs-sgd1e-4/acc/ci}{[$-$11.3, $-$5.0]}
\pndef{e13d/cifar100-10t/ewcl100/shared/adaml21e-4-vs-sgd1e-4/acc/diff}{$-$8.2}
\pndef{e13d/cifar100-10t/ewcl100/shared/adaml21e-4-vs-sgd1e-4/acc/hw}{3.1}
\pndef{e13d/cifar100-10t/ewcl100/shared/adaml21e-4-vs-sgd1e-4/acc/n}{5}
\pndef{e13d/cifar100-10t/ewcl100/shared/adaml21e-4-vs-sgd1e-4/acc/p}{0.002}
\pndef{e13d/cifar100-10t/ewcl100/shared/adaml21e-4-vs-sgd1e-4/acc/wins}{0/5}
\pndef{e13d/cifar100-10t/ewcl100/shared/adaml21e-4-vs-sgd1e-4/probe/ci}{[$+$10.3, $+$12.5]}
\pndef{e13d/cifar100-10t/ewcl100/shared/adaml21e-4-vs-sgd1e-4/probe/diff}{$+$11.4}
\pndef{e13d/cifar100-10t/ewcl100/shared/adaml21e-4-vs-sgd1e-4/probe/hw}{1.1}
\pndef{e13d/cifar100-10t/ewcl100/shared/adaml21e-4-vs-sgd1e-4/probe/n}{5}
\pndef{e13d/cifar100-10t/ewcl100/shared/adaml21e-4-vs-sgd1e-4/probe/p}{$<$0.001}
\pndef{e13d/cifar100-10t/ewcl100/shared/adaml21e-4-vs-sgd1e-4/probe/wins}{5/5}
\pndef{e13d/cifar100-10t/ewcl100/shared/adaml25e-4-vs-adam0/acc/ci}{[$-$9.1, $-$3.3]}
\pndef{e13d/cifar100-10t/ewcl100/shared/adaml25e-4-vs-adam0/acc/diff}{$-$6.2}
\pndef{e13d/cifar100-10t/ewcl100/shared/adaml25e-4-vs-adam0/acc/hw}{2.9}
\pndef{e13d/cifar100-10t/ewcl100/shared/adaml25e-4-vs-adam0/acc/n}{5}
\pndef{e13d/cifar100-10t/ewcl100/shared/adaml25e-4-vs-adam0/acc/p}{0.004}
\pndef{e13d/cifar100-10t/ewcl100/shared/adaml25e-4-vs-adam0/acc/wins}{0/5}
\pndef{e13d/cifar100-10t/ewcl100/shared/adaml25e-4-vs-adam0/probe/ci}{[$-$1.1, $+$0.8]}
\pndef{e13d/cifar100-10t/ewcl100/shared/adaml25e-4-vs-adam0/probe/diff}{$-$0.2}
\pndef{e13d/cifar100-10t/ewcl100/shared/adaml25e-4-vs-adam0/probe/hw}{0.9}
\pndef{e13d/cifar100-10t/ewcl100/shared/adaml25e-4-vs-adam0/probe/n}{5}
\pndef{e13d/cifar100-10t/ewcl100/shared/adaml25e-4-vs-adam0/probe/p}{0.652}
\pndef{e13d/cifar100-10t/ewcl100/shared/adaml25e-4-vs-adam0/probe/wins}{2/5}
\pndef{e13d/cifar100-10t/ewcl100/shared/adaml25e-4-vs-adaml21e-4/acc/ci}{[$-$1.0, $+$1.1]}
\pndef{e13d/cifar100-10t/ewcl100/shared/adaml25e-4-vs-adaml21e-4/acc/diff}{0.0}
\pndef{e13d/cifar100-10t/ewcl100/shared/adaml25e-4-vs-adaml21e-4/acc/hw}{1.0}
\pndef{e13d/cifar100-10t/ewcl100/shared/adaml25e-4-vs-adaml21e-4/acc/n}{5}
\pndef{e13d/cifar100-10t/ewcl100/shared/adaml25e-4-vs-adaml21e-4/acc/p}{0.910}
\pndef{e13d/cifar100-10t/ewcl100/shared/adaml25e-4-vs-adaml21e-4/acc/wins}{3/5}
\pndef{e13d/cifar100-10t/ewcl100/shared/adaml25e-4-vs-adaml21e-4/probe/ci}{[$-$0.7, $+$0.1]}
\pndef{e13d/cifar100-10t/ewcl100/shared/adaml25e-4-vs-adaml21e-4/probe/diff}{$-$0.3}
\pndef{e13d/cifar100-10t/ewcl100/shared/adaml25e-4-vs-adaml21e-4/probe/hw}{0.4}
\pndef{e13d/cifar100-10t/ewcl100/shared/adaml25e-4-vs-adaml21e-4/probe/n}{5}
\pndef{e13d/cifar100-10t/ewcl100/shared/adaml25e-4-vs-adaml21e-4/probe/p}{0.138}
\pndef{e13d/cifar100-10t/ewcl100/shared/adaml25e-4-vs-adaml21e-4/probe/wins}{2/5}
\pndef{e13d/cifar100-10t/ewcl100/shared/adaml25e-4-vs-adamw0.05/acc/ci}{[$-$9.0, $-$4.2]}
\pndef{e13d/cifar100-10t/ewcl100/shared/adaml25e-4-vs-adamw0.05/acc/diff}{$-$6.6}
\pndef{e13d/cifar100-10t/ewcl100/shared/adaml25e-4-vs-adamw0.05/acc/hw}{2.4}
\pndef{e13d/cifar100-10t/ewcl100/shared/adaml25e-4-vs-adamw0.05/acc/n}{5}
\pndef{e13d/cifar100-10t/ewcl100/shared/adaml25e-4-vs-adamw0.05/acc/p}{0.002}
\pndef{e13d/cifar100-10t/ewcl100/shared/adaml25e-4-vs-adamw0.05/acc/wins}{0/5}
\pndef{e13d/cifar100-10t/ewcl100/shared/adaml25e-4-vs-adamw0.05/probe/ci}{[$-$1.8, $+$0.3]}
\pndef{e13d/cifar100-10t/ewcl100/shared/adaml25e-4-vs-adamw0.05/probe/diff}{$-$0.8}
\pndef{e13d/cifar100-10t/ewcl100/shared/adaml25e-4-vs-adamw0.05/probe/hw}{1.1}
\pndef{e13d/cifar100-10t/ewcl100/shared/adaml25e-4-vs-adamw0.05/probe/n}{5}
\pndef{e13d/cifar100-10t/ewcl100/shared/adaml25e-4-vs-adamw0.05/probe/p}{0.111}
\pndef{e13d/cifar100-10t/ewcl100/shared/adaml25e-4-vs-adamw0.05/probe/wins}{1/5}
\pndef{e13d/cifar100-10t/ewcl100/shared/adaml25e-4-vs-sgd1e-4/acc/ci}{[$-$10.9, $-$5.3]}
\pndef{e13d/cifar100-10t/ewcl100/shared/adaml25e-4-vs-sgd1e-4/acc/diff}{$-$8.1}
\pndef{e13d/cifar100-10t/ewcl100/shared/adaml25e-4-vs-sgd1e-4/acc/hw}{2.8}
\pndef{e13d/cifar100-10t/ewcl100/shared/adaml25e-4-vs-sgd1e-4/acc/n}{5}
\pndef{e13d/cifar100-10t/ewcl100/shared/adaml25e-4-vs-sgd1e-4/acc/p}{0.001}
\pndef{e13d/cifar100-10t/ewcl100/shared/adaml25e-4-vs-sgd1e-4/acc/wins}{0/5}
\pndef{e13d/cifar100-10t/ewcl100/shared/adaml25e-4-vs-sgd1e-4/probe/ci}{[$+$9.9, $+$12.3]}
\pndef{e13d/cifar100-10t/ewcl100/shared/adaml25e-4-vs-sgd1e-4/probe/diff}{$+$11.1}
\pndef{e13d/cifar100-10t/ewcl100/shared/adaml25e-4-vs-sgd1e-4/probe/hw}{1.2}
\pndef{e13d/cifar100-10t/ewcl100/shared/adaml25e-4-vs-sgd1e-4/probe/n}{5}
\pndef{e13d/cifar100-10t/ewcl100/shared/adaml25e-4-vs-sgd1e-4/probe/p}{$<$0.001}
\pndef{e13d/cifar100-10t/ewcl100/shared/adaml25e-4-vs-sgd1e-4/probe/wins}{5/5}
\pndef{e13d/cifar100-10t/ewcl100/shared/adamw0.05-vs-adam0/acc/ci}{[$-$1.6, $+$2.4]}
\pndef{e13d/cifar100-10t/ewcl100/shared/adamw0.05-vs-adam0/acc/diff}{$+$0.4}
\pndef{e13d/cifar100-10t/ewcl100/shared/adamw0.05-vs-adam0/acc/hw}{2.0}
\pndef{e13d/cifar100-10t/ewcl100/shared/adamw0.05-vs-adam0/acc/n}{5}
\pndef{e13d/cifar100-10t/ewcl100/shared/adamw0.05-vs-adam0/acc/p}{0.592}
\pndef{e13d/cifar100-10t/ewcl100/shared/adamw0.05-vs-adam0/acc/wins}{4/5}
\pndef{e13d/cifar100-10t/ewcl100/shared/adamw0.05-vs-adam0/probe/ci}{[0.0, $+$1.2]}
\pndef{e13d/cifar100-10t/ewcl100/shared/adamw0.05-vs-adam0/probe/diff}{$+$0.6}
\pndef{e13d/cifar100-10t/ewcl100/shared/adamw0.05-vs-adam0/probe/hw}{0.6}
\pndef{e13d/cifar100-10t/ewcl100/shared/adamw0.05-vs-adam0/probe/n}{5}
\pndef{e13d/cifar100-10t/ewcl100/shared/adamw0.05-vs-adam0/probe/p}{0.050}
\pndef{e13d/cifar100-10t/ewcl100/shared/adamw0.05-vs-adam0/probe/wins}{5/5}
\pndef{e13d/cifar100-10t/ewcl100/shared/adamw0.05-vs-adaml21e-4/acc/ci}{[$+$3.3, $+$10.0]}
\pndef{e13d/cifar100-10t/ewcl100/shared/adamw0.05-vs-adaml21e-4/acc/diff}{$+$6.7}
\pndef{e13d/cifar100-10t/ewcl100/shared/adamw0.05-vs-adaml21e-4/acc/hw}{3.3}
\pndef{e13d/cifar100-10t/ewcl100/shared/adamw0.05-vs-adaml21e-4/acc/n}{5}
\pndef{e13d/cifar100-10t/ewcl100/shared/adamw0.05-vs-adaml21e-4/acc/p}{0.005}
\pndef{e13d/cifar100-10t/ewcl100/shared/adamw0.05-vs-adaml21e-4/acc/wins}{5/5}
\pndef{e13d/cifar100-10t/ewcl100/shared/adamw0.05-vs-adaml21e-4/probe/ci}{[$-$0.2, $+$1.1]}
\pndef{e13d/cifar100-10t/ewcl100/shared/adamw0.05-vs-adaml21e-4/probe/diff}{$+$0.5}
\pndef{e13d/cifar100-10t/ewcl100/shared/adamw0.05-vs-adaml21e-4/probe/hw}{0.7}
\pndef{e13d/cifar100-10t/ewcl100/shared/adamw0.05-vs-adaml21e-4/probe/n}{5}
\pndef{e13d/cifar100-10t/ewcl100/shared/adamw0.05-vs-adaml21e-4/probe/p}{0.113}
\pndef{e13d/cifar100-10t/ewcl100/shared/adamw0.05-vs-adaml21e-4/probe/wins}{4/5}
\pndef{e13d/cifar100-10t/ewcl100/shared/adamw0.05-vs-adaml25e-4/acc/ci}{[$+$4.2, $+$9.0]}
\pndef{e13d/cifar100-10t/ewcl100/shared/adamw0.05-vs-adaml25e-4/acc/diff}{$+$6.6}
\pndef{e13d/cifar100-10t/ewcl100/shared/adamw0.05-vs-adaml25e-4/acc/hw}{2.4}
\pndef{e13d/cifar100-10t/ewcl100/shared/adamw0.05-vs-adaml25e-4/acc/n}{5}
\pndef{e13d/cifar100-10t/ewcl100/shared/adamw0.05-vs-adaml25e-4/acc/p}{0.002}
\pndef{e13d/cifar100-10t/ewcl100/shared/adamw0.05-vs-adaml25e-4/acc/wins}{5/5}
\pndef{e13d/cifar100-10t/ewcl100/shared/adamw0.05-vs-adaml25e-4/probe/ci}{[$-$0.3, $+$1.8]}
\pndef{e13d/cifar100-10t/ewcl100/shared/adamw0.05-vs-adaml25e-4/probe/diff}{$+$0.8}
\pndef{e13d/cifar100-10t/ewcl100/shared/adamw0.05-vs-adaml25e-4/probe/hw}{1.1}
\pndef{e13d/cifar100-10t/ewcl100/shared/adamw0.05-vs-adaml25e-4/probe/n}{5}
\pndef{e13d/cifar100-10t/ewcl100/shared/adamw0.05-vs-adaml25e-4/probe/p}{0.111}
\pndef{e13d/cifar100-10t/ewcl100/shared/adamw0.05-vs-adaml25e-4/probe/wins}{4/5}
\pndef{e13d/cifar100-10t/ewcl100/shared/adamw0.05-vs-sgd1e-4/acc/ci}{[$-$5.1, $+$2.1]}
\pndef{e13d/cifar100-10t/ewcl100/shared/adamw0.05-vs-sgd1e-4/acc/diff}{$-$1.5}
\pndef{e13d/cifar100-10t/ewcl100/shared/adamw0.05-vs-sgd1e-4/acc/hw}{3.6}
\pndef{e13d/cifar100-10t/ewcl100/shared/adamw0.05-vs-sgd1e-4/acc/n}{5}
\pndef{e13d/cifar100-10t/ewcl100/shared/adamw0.05-vs-sgd1e-4/acc/p}{0.316}
\pndef{e13d/cifar100-10t/ewcl100/shared/adamw0.05-vs-sgd1e-4/acc/wins}{2/5}
\pndef{e13d/cifar100-10t/ewcl100/shared/adamw0.05-vs-sgd1e-4/probe/ci}{[$+$10.4, $+$13.3]}
\pndef{e13d/cifar100-10t/ewcl100/shared/adamw0.05-vs-sgd1e-4/probe/diff}{$+$11.9}
\pndef{e13d/cifar100-10t/ewcl100/shared/adamw0.05-vs-sgd1e-4/probe/hw}{1.4}
\pndef{e13d/cifar100-10t/ewcl100/shared/adamw0.05-vs-sgd1e-4/probe/n}{5}
\pndef{e13d/cifar100-10t/ewcl100/shared/adamw0.05-vs-sgd1e-4/probe/p}{$<$0.001}
\pndef{e13d/cifar100-10t/ewcl100/shared/adamw0.05-vs-sgd1e-4/probe/wins}{5/5}
\pndef{e13d/cifar100-10t/lwf/shared/adaml21e-4-vs-adam0/acc/ci}{[$-$9.7, $-$6.8]}
\pndef{e13d/cifar100-10t/lwf/shared/adaml21e-4-vs-adam0/acc/diff}{$-$8.3}
\pndef{e13d/cifar100-10t/lwf/shared/adaml21e-4-vs-adam0/acc/hw}{1.4}
\pndef{e13d/cifar100-10t/lwf/shared/adaml21e-4-vs-adam0/acc/n}{5}
\pndef{e13d/cifar100-10t/lwf/shared/adaml21e-4-vs-adam0/acc/p}{$<$0.001}
\pndef{e13d/cifar100-10t/lwf/shared/adaml21e-4-vs-adam0/acc/wins}{0/5}
\pndef{e13d/cifar100-10t/lwf/shared/adaml21e-4-vs-adam0/probe/ci}{[$-$2.7, $-$1.2]}
\pndef{e13d/cifar100-10t/lwf/shared/adaml21e-4-vs-adam0/probe/diff}{$-$2.0}
\pndef{e13d/cifar100-10t/lwf/shared/adaml21e-4-vs-adam0/probe/hw}{0.8}
\pndef{e13d/cifar100-10t/lwf/shared/adaml21e-4-vs-adam0/probe/n}{5}
\pndef{e13d/cifar100-10t/lwf/shared/adaml21e-4-vs-adam0/probe/p}{0.002}
\pndef{e13d/cifar100-10t/lwf/shared/adaml21e-4-vs-adam0/probe/wins}{0/5}
\pndef{e13d/cifar100-10t/lwf/shared/adaml21e-4-vs-adaml25e-4/acc/ci}{[$+$12.6, $+$25.6]}
\pndef{e13d/cifar100-10t/lwf/shared/adaml21e-4-vs-adaml25e-4/acc/diff}{$+$19.1}
\pndef{e13d/cifar100-10t/lwf/shared/adaml21e-4-vs-adaml25e-4/acc/hw}{6.5}
\pndef{e13d/cifar100-10t/lwf/shared/adaml21e-4-vs-adaml25e-4/acc/n}{5}
\pndef{e13d/cifar100-10t/lwf/shared/adaml21e-4-vs-adaml25e-4/acc/p}{0.001}
\pndef{e13d/cifar100-10t/lwf/shared/adaml21e-4-vs-adaml25e-4/acc/wins}{5/5}
\pndef{e13d/cifar100-10t/lwf/shared/adaml21e-4-vs-adaml25e-4/probe/ci}{[$+$2.6, $+$7.3]}
\pndef{e13d/cifar100-10t/lwf/shared/adaml21e-4-vs-adaml25e-4/probe/diff}{$+$4.9}
\pndef{e13d/cifar100-10t/lwf/shared/adaml21e-4-vs-adaml25e-4/probe/hw}{2.3}
\pndef{e13d/cifar100-10t/lwf/shared/adaml21e-4-vs-adaml25e-4/probe/n}{5}
\pndef{e13d/cifar100-10t/lwf/shared/adaml21e-4-vs-adaml25e-4/probe/p}{0.004}
\pndef{e13d/cifar100-10t/lwf/shared/adaml21e-4-vs-adaml25e-4/probe/wins}{5/5}
\pndef{e13d/cifar100-10t/lwf/shared/adaml21e-4-vs-adamw0.05/acc/ci}{[$-$9.8, $-$6.1]}
\pndef{e13d/cifar100-10t/lwf/shared/adaml21e-4-vs-adamw0.05/acc/diff}{$-$7.9}
\pndef{e13d/cifar100-10t/lwf/shared/adaml21e-4-vs-adamw0.05/acc/hw}{1.9}
\pndef{e13d/cifar100-10t/lwf/shared/adaml21e-4-vs-adamw0.05/acc/n}{5}
\pndef{e13d/cifar100-10t/lwf/shared/adaml21e-4-vs-adamw0.05/acc/p}{$<$0.001}
\pndef{e13d/cifar100-10t/lwf/shared/adaml21e-4-vs-adamw0.05/acc/wins}{0/5}
\pndef{e13d/cifar100-10t/lwf/shared/adaml21e-4-vs-adamw0.05/probe/ci}{[$-$2.4, $-$1.4]}
\pndef{e13d/cifar100-10t/lwf/shared/adaml21e-4-vs-adamw0.05/probe/diff}{$-$1.9}
\pndef{e13d/cifar100-10t/lwf/shared/adaml21e-4-vs-adamw0.05/probe/hw}{0.5}
\pndef{e13d/cifar100-10t/lwf/shared/adaml21e-4-vs-adamw0.05/probe/n}{5}
\pndef{e13d/cifar100-10t/lwf/shared/adaml21e-4-vs-adamw0.05/probe/p}{$<$0.001}
\pndef{e13d/cifar100-10t/lwf/shared/adaml21e-4-vs-adamw0.05/probe/wins}{0/5}
\pndef{e13d/cifar100-10t/lwf/shared/adaml21e-4-vs-sgd1e-4/acc/ci}{[$-$10.1, $-$2.3]}
\pndef{e13d/cifar100-10t/lwf/shared/adaml21e-4-vs-sgd1e-4/acc/diff}{$-$6.2}
\pndef{e13d/cifar100-10t/lwf/shared/adaml21e-4-vs-sgd1e-4/acc/hw}{3.9}
\pndef{e13d/cifar100-10t/lwf/shared/adaml21e-4-vs-sgd1e-4/acc/n}{5}
\pndef{e13d/cifar100-10t/lwf/shared/adaml21e-4-vs-sgd1e-4/acc/p}{0.011}
\pndef{e13d/cifar100-10t/lwf/shared/adaml21e-4-vs-sgd1e-4/acc/wins}{0/5}
\pndef{e13d/cifar100-10t/lwf/shared/adaml21e-4-vs-sgd1e-4/probe/ci}{[$+$0.6, $+$4.5]}
\pndef{e13d/cifar100-10t/lwf/shared/adaml21e-4-vs-sgd1e-4/probe/diff}{$+$2.5}
\pndef{e13d/cifar100-10t/lwf/shared/adaml21e-4-vs-sgd1e-4/probe/hw}{1.9}
\pndef{e13d/cifar100-10t/lwf/shared/adaml21e-4-vs-sgd1e-4/probe/n}{5}
\pndef{e13d/cifar100-10t/lwf/shared/adaml21e-4-vs-sgd1e-4/probe/p}{0.021}
\pndef{e13d/cifar100-10t/lwf/shared/adaml21e-4-vs-sgd1e-4/probe/wins}{5/5}
\pndef{e13d/cifar100-10t/lwf/shared/adaml25e-4-vs-adam0/acc/ci}{[$-$35.2, $-$19.6]}
\pndef{e13d/cifar100-10t/lwf/shared/adaml25e-4-vs-adam0/acc/diff}{$-$27.4}
\pndef{e13d/cifar100-10t/lwf/shared/adaml25e-4-vs-adam0/acc/hw}{7.8}
\pndef{e13d/cifar100-10t/lwf/shared/adaml25e-4-vs-adam0/acc/n}{5}
\pndef{e13d/cifar100-10t/lwf/shared/adaml25e-4-vs-adam0/acc/p}{$<$0.001}
\pndef{e13d/cifar100-10t/lwf/shared/adaml25e-4-vs-adam0/acc/wins}{0/5}
\pndef{e13d/cifar100-10t/lwf/shared/adaml25e-4-vs-adam0/probe/ci}{[$-$9.4, $-$4.4]}
\pndef{e13d/cifar100-10t/lwf/shared/adaml25e-4-vs-adam0/probe/diff}{$-$6.9}
\pndef{e13d/cifar100-10t/lwf/shared/adaml25e-4-vs-adam0/probe/hw}{2.5}
\pndef{e13d/cifar100-10t/lwf/shared/adaml25e-4-vs-adam0/probe/n}{5}
\pndef{e13d/cifar100-10t/lwf/shared/adaml25e-4-vs-adam0/probe/p}{0.001}
\pndef{e13d/cifar100-10t/lwf/shared/adaml25e-4-vs-adam0/probe/wins}{0/5}
\pndef{e13d/cifar100-10t/lwf/shared/adaml25e-4-vs-adaml21e-4/acc/ci}{[$-$25.6, $-$12.6]}
\pndef{e13d/cifar100-10t/lwf/shared/adaml25e-4-vs-adaml21e-4/acc/diff}{$-$19.1}
\pndef{e13d/cifar100-10t/lwf/shared/adaml25e-4-vs-adaml21e-4/acc/hw}{6.5}
\pndef{e13d/cifar100-10t/lwf/shared/adaml25e-4-vs-adaml21e-4/acc/n}{5}
\pndef{e13d/cifar100-10t/lwf/shared/adaml25e-4-vs-adaml21e-4/acc/p}{0.001}
\pndef{e13d/cifar100-10t/lwf/shared/adaml25e-4-vs-adaml21e-4/acc/wins}{0/5}
\pndef{e13d/cifar100-10t/lwf/shared/adaml25e-4-vs-adaml21e-4/probe/ci}{[$-$7.3, $-$2.6]}
\pndef{e13d/cifar100-10t/lwf/shared/adaml25e-4-vs-adaml21e-4/probe/diff}{$-$4.9}
\pndef{e13d/cifar100-10t/lwf/shared/adaml25e-4-vs-adaml21e-4/probe/hw}{2.3}
\pndef{e13d/cifar100-10t/lwf/shared/adaml25e-4-vs-adaml21e-4/probe/n}{5}
\pndef{e13d/cifar100-10t/lwf/shared/adaml25e-4-vs-adaml21e-4/probe/p}{0.004}
\pndef{e13d/cifar100-10t/lwf/shared/adaml25e-4-vs-adaml21e-4/probe/wins}{0/5}
\pndef{e13d/cifar100-10t/lwf/shared/adaml25e-4-vs-adamw0.05/acc/ci}{[$-$35.0, $-$19.0]}
\pndef{e13d/cifar100-10t/lwf/shared/adaml25e-4-vs-adamw0.05/acc/diff}{$-$27.0}
\pndef{e13d/cifar100-10t/lwf/shared/adaml25e-4-vs-adamw0.05/acc/hw}{8.0}
\pndef{e13d/cifar100-10t/lwf/shared/adaml25e-4-vs-adamw0.05/acc/n}{5}
\pndef{e13d/cifar100-10t/lwf/shared/adaml25e-4-vs-adamw0.05/acc/p}{$<$0.001}
\pndef{e13d/cifar100-10t/lwf/shared/adaml25e-4-vs-adamw0.05/acc/wins}{0/5}
\pndef{e13d/cifar100-10t/lwf/shared/adaml25e-4-vs-adamw0.05/probe/ci}{[$-$9.3, $-$4.4]}
\pndef{e13d/cifar100-10t/lwf/shared/adaml25e-4-vs-adamw0.05/probe/diff}{$-$6.9}
\pndef{e13d/cifar100-10t/lwf/shared/adaml25e-4-vs-adamw0.05/probe/hw}{2.5}
\pndef{e13d/cifar100-10t/lwf/shared/adaml25e-4-vs-adamw0.05/probe/n}{5}
\pndef{e13d/cifar100-10t/lwf/shared/adaml25e-4-vs-adamw0.05/probe/p}{0.002}
\pndef{e13d/cifar100-10t/lwf/shared/adaml25e-4-vs-adamw0.05/probe/wins}{0/5}
\pndef{e13d/cifar100-10t/lwf/shared/adaml25e-4-vs-sgd1e-4/acc/ci}{[$-$35.6, $-$15.1]}
\pndef{e13d/cifar100-10t/lwf/shared/adaml25e-4-vs-sgd1e-4/acc/diff}{$-$25.3}
\pndef{e13d/cifar100-10t/lwf/shared/adaml25e-4-vs-sgd1e-4/acc/hw}{10.2}
\pndef{e13d/cifar100-10t/lwf/shared/adaml25e-4-vs-sgd1e-4/acc/n}{5}
\pndef{e13d/cifar100-10t/lwf/shared/adaml25e-4-vs-sgd1e-4/acc/p}{0.002}
\pndef{e13d/cifar100-10t/lwf/shared/adaml25e-4-vs-sgd1e-4/acc/wins}{0/5}
\pndef{e13d/cifar100-10t/lwf/shared/adaml25e-4-vs-sgd1e-4/probe/ci}{[$-$6.1, $+$1.3]}
\pndef{e13d/cifar100-10t/lwf/shared/adaml25e-4-vs-sgd1e-4/probe/diff}{$-$2.4}
\pndef{e13d/cifar100-10t/lwf/shared/adaml25e-4-vs-sgd1e-4/probe/hw}{3.7}
\pndef{e13d/cifar100-10t/lwf/shared/adaml25e-4-vs-sgd1e-4/probe/n}{5}
\pndef{e13d/cifar100-10t/lwf/shared/adaml25e-4-vs-sgd1e-4/probe/p}{0.145}
\pndef{e13d/cifar100-10t/lwf/shared/adaml25e-4-vs-sgd1e-4/probe/wins}{0/5}
\pndef{e13d/cifar100-10t/lwf/shared/adamw0.05-vs-adam0/acc/ci}{[$-$1.0, $+$0.3]}
\pndef{e13d/cifar100-10t/lwf/shared/adamw0.05-vs-adam0/acc/diff}{$-$0.4}
\pndef{e13d/cifar100-10t/lwf/shared/adamw0.05-vs-adam0/acc/hw}{0.7}
\pndef{e13d/cifar100-10t/lwf/shared/adamw0.05-vs-adam0/acc/n}{5}
\pndef{e13d/cifar100-10t/lwf/shared/adamw0.05-vs-adam0/acc/p}{0.203}
\pndef{e13d/cifar100-10t/lwf/shared/adamw0.05-vs-adam0/acc/wins}{1/5}
\pndef{e13d/cifar100-10t/lwf/shared/adamw0.05-vs-adam0/probe/ci}{[$-$0.5, $+$0.4]}
\pndef{e13d/cifar100-10t/lwf/shared/adamw0.05-vs-adam0/probe/diff}{0.0}
\pndef{e13d/cifar100-10t/lwf/shared/adamw0.05-vs-adam0/probe/hw}{0.4}
\pndef{e13d/cifar100-10t/lwf/shared/adamw0.05-vs-adam0/probe/n}{5}
\pndef{e13d/cifar100-10t/lwf/shared/adamw0.05-vs-adam0/probe/p}{0.781}
\pndef{e13d/cifar100-10t/lwf/shared/adamw0.05-vs-adam0/probe/wins}{3/5}
\pndef{e13d/cifar100-10t/lwf/shared/adamw0.05-vs-adaml21e-4/acc/ci}{[$+$6.1, $+$9.8]}
\pndef{e13d/cifar100-10t/lwf/shared/adamw0.05-vs-adaml21e-4/acc/diff}{$+$7.9}
\pndef{e13d/cifar100-10t/lwf/shared/adamw0.05-vs-adaml21e-4/acc/hw}{1.9}
\pndef{e13d/cifar100-10t/lwf/shared/adamw0.05-vs-adaml21e-4/acc/n}{5}
\pndef{e13d/cifar100-10t/lwf/shared/adamw0.05-vs-adaml21e-4/acc/p}{$<$0.001}
\pndef{e13d/cifar100-10t/lwf/shared/adamw0.05-vs-adaml21e-4/acc/wins}{5/5}
\pndef{e13d/cifar100-10t/lwf/shared/adamw0.05-vs-adaml21e-4/probe/ci}{[$+$1.4, $+$2.4]}
\pndef{e13d/cifar100-10t/lwf/shared/adamw0.05-vs-adaml21e-4/probe/diff}{$+$1.9}
\pndef{e13d/cifar100-10t/lwf/shared/adamw0.05-vs-adaml21e-4/probe/hw}{0.5}
\pndef{e13d/cifar100-10t/lwf/shared/adamw0.05-vs-adaml21e-4/probe/n}{5}
\pndef{e13d/cifar100-10t/lwf/shared/adamw0.05-vs-adaml21e-4/probe/p}{$<$0.001}
\pndef{e13d/cifar100-10t/lwf/shared/adamw0.05-vs-adaml21e-4/probe/wins}{5/5}
\pndef{e13d/cifar100-10t/lwf/shared/adamw0.05-vs-adaml25e-4/acc/ci}{[$+$19.0, $+$35.0]}
\pndef{e13d/cifar100-10t/lwf/shared/adamw0.05-vs-adaml25e-4/acc/diff}{$+$27.0}
\pndef{e13d/cifar100-10t/lwf/shared/adamw0.05-vs-adaml25e-4/acc/hw}{8.0}
\pndef{e13d/cifar100-10t/lwf/shared/adamw0.05-vs-adaml25e-4/acc/n}{5}
\pndef{e13d/cifar100-10t/lwf/shared/adamw0.05-vs-adaml25e-4/acc/p}{$<$0.001}
\pndef{e13d/cifar100-10t/lwf/shared/adamw0.05-vs-adaml25e-4/acc/wins}{5/5}
\pndef{e13d/cifar100-10t/lwf/shared/adamw0.05-vs-adaml25e-4/probe/ci}{[$+$4.4, $+$9.3]}
\pndef{e13d/cifar100-10t/lwf/shared/adamw0.05-vs-adaml25e-4/probe/diff}{$+$6.9}
\pndef{e13d/cifar100-10t/lwf/shared/adamw0.05-vs-adaml25e-4/probe/hw}{2.5}
\pndef{e13d/cifar100-10t/lwf/shared/adamw0.05-vs-adaml25e-4/probe/n}{5}
\pndef{e13d/cifar100-10t/lwf/shared/adamw0.05-vs-adaml25e-4/probe/p}{0.002}
\pndef{e13d/cifar100-10t/lwf/shared/adamw0.05-vs-adaml25e-4/probe/wins}{5/5}
\pndef{e13d/cifar100-10t/lwf/shared/adamw0.05-vs-sgd1e-4/acc/ci}{[$-$0.8, $+$4.2]}
\pndef{e13d/cifar100-10t/lwf/shared/adamw0.05-vs-sgd1e-4/acc/diff}{$+$1.7}
\pndef{e13d/cifar100-10t/lwf/shared/adamw0.05-vs-sgd1e-4/acc/hw}{2.5}
\pndef{e13d/cifar100-10t/lwf/shared/adamw0.05-vs-sgd1e-4/acc/n}{5}
\pndef{e13d/cifar100-10t/lwf/shared/adamw0.05-vs-sgd1e-4/acc/p}{0.136}
\pndef{e13d/cifar100-10t/lwf/shared/adamw0.05-vs-sgd1e-4/acc/wins}{4/5}
\pndef{e13d/cifar100-10t/lwf/shared/adamw0.05-vs-sgd1e-4/probe/ci}{[$+$2.9, $+$6.0]}
\pndef{e13d/cifar100-10t/lwf/shared/adamw0.05-vs-sgd1e-4/probe/diff}{$+$4.5}
\pndef{e13d/cifar100-10t/lwf/shared/adamw0.05-vs-sgd1e-4/probe/hw}{1.5}
\pndef{e13d/cifar100-10t/lwf/shared/adamw0.05-vs-sgd1e-4/probe/n}{5}
\pndef{e13d/cifar100-10t/lwf/shared/adamw0.05-vs-sgd1e-4/probe/p}{0.001}
\pndef{e13d/cifar100-10t/lwf/shared/adamw0.05-vs-sgd1e-4/probe/wins}{5/5}
\pndef{e13d/cifar100-10t/uniform/shared/adaml21e-4-vs-adam0/acc/ci}{[$-$13.4, $-$3.1]}
\pndef{e13d/cifar100-10t/uniform/shared/adaml21e-4-vs-adam0/acc/diff}{$-$8.3}
\pndef{e13d/cifar100-10t/uniform/shared/adaml21e-4-vs-adam0/acc/hw}{5.2}
\pndef{e13d/cifar100-10t/uniform/shared/adaml21e-4-vs-adam0/acc/n}{5}
\pndef{e13d/cifar100-10t/uniform/shared/adaml21e-4-vs-adam0/acc/p}{0.011}
\pndef{e13d/cifar100-10t/uniform/shared/adaml21e-4-vs-adam0/acc/wins}{0/5}
\pndef{e13d/cifar100-10t/uniform/shared/adaml21e-4-vs-adam0/probe/ci}{[$-$11.4, $-$6.7]}
\pndef{e13d/cifar100-10t/uniform/shared/adaml21e-4-vs-adam0/probe/diff}{$-$9.0}
\pndef{e13d/cifar100-10t/uniform/shared/adaml21e-4-vs-adam0/probe/hw}{2.4}
\pndef{e13d/cifar100-10t/uniform/shared/adaml21e-4-vs-adam0/probe/n}{5}
\pndef{e13d/cifar100-10t/uniform/shared/adaml21e-4-vs-adam0/probe/p}{$<$0.001}
\pndef{e13d/cifar100-10t/uniform/shared/adaml21e-4-vs-adam0/probe/wins}{0/5}
\pndef{e13d/cifar100-10t/uniform/shared/adaml21e-4-vs-adaml25e-4/acc/ci}{[$-$3.4, $+$2.4]}
\pndef{e13d/cifar100-10t/uniform/shared/adaml21e-4-vs-adaml25e-4/acc/diff}{$-$0.5}
\pndef{e13d/cifar100-10t/uniform/shared/adaml21e-4-vs-adaml25e-4/acc/hw}{2.9}
\pndef{e13d/cifar100-10t/uniform/shared/adaml21e-4-vs-adaml25e-4/acc/n}{5}
\pndef{e13d/cifar100-10t/uniform/shared/adaml21e-4-vs-adaml25e-4/acc/p}{0.658}
\pndef{e13d/cifar100-10t/uniform/shared/adaml21e-4-vs-adaml25e-4/acc/wins}{2/5}
\pndef{e13d/cifar100-10t/uniform/shared/adaml21e-4-vs-adaml25e-4/probe/ci}{[$+$5.7, $+$9.8]}
\pndef{e13d/cifar100-10t/uniform/shared/adaml21e-4-vs-adaml25e-4/probe/diff}{$+$7.7}
\pndef{e13d/cifar100-10t/uniform/shared/adaml21e-4-vs-adaml25e-4/probe/hw}{2.0}
\pndef{e13d/cifar100-10t/uniform/shared/adaml21e-4-vs-adaml25e-4/probe/n}{5}
\pndef{e13d/cifar100-10t/uniform/shared/adaml21e-4-vs-adaml25e-4/probe/p}{$<$0.001}
\pndef{e13d/cifar100-10t/uniform/shared/adaml21e-4-vs-adaml25e-4/probe/wins}{5/5}
\pndef{e13d/cifar100-10t/uniform/shared/adaml21e-4-vs-adamw0.05/acc/ci}{[$-$11.3, $-$1.1]}
\pndef{e13d/cifar100-10t/uniform/shared/adaml21e-4-vs-adamw0.05/acc/diff}{$-$6.2}
\pndef{e13d/cifar100-10t/uniform/shared/adaml21e-4-vs-adamw0.05/acc/hw}{5.1}
\pndef{e13d/cifar100-10t/uniform/shared/adaml21e-4-vs-adamw0.05/acc/n}{5}
\pndef{e13d/cifar100-10t/uniform/shared/adaml21e-4-vs-adamw0.05/acc/p}{0.028}
\pndef{e13d/cifar100-10t/uniform/shared/adaml21e-4-vs-adamw0.05/acc/wins}{0/5}
\pndef{e13d/cifar100-10t/uniform/shared/adaml21e-4-vs-adamw0.05/probe/ci}{[$-$12.1, $-$5.3]}
\pndef{e13d/cifar100-10t/uniform/shared/adaml21e-4-vs-adamw0.05/probe/diff}{$-$8.7}
\pndef{e13d/cifar100-10t/uniform/shared/adaml21e-4-vs-adamw0.05/probe/hw}{3.4}
\pndef{e13d/cifar100-10t/uniform/shared/adaml21e-4-vs-adamw0.05/probe/n}{5}
\pndef{e13d/cifar100-10t/uniform/shared/adaml21e-4-vs-adamw0.05/probe/p}{0.002}
\pndef{e13d/cifar100-10t/uniform/shared/adaml21e-4-vs-adamw0.05/probe/wins}{0/5}
\pndef{e13d/cifar100-10t/uniform/shared/adaml21e-4-vs-sgd1e-4/acc/ci}{[$-$24.0, $-$14.2]}
\pndef{e13d/cifar100-10t/uniform/shared/adaml21e-4-vs-sgd1e-4/acc/diff}{$-$19.1}
\pndef{e13d/cifar100-10t/uniform/shared/adaml21e-4-vs-sgd1e-4/acc/hw}{4.9}
\pndef{e13d/cifar100-10t/uniform/shared/adaml21e-4-vs-sgd1e-4/acc/n}{5}
\pndef{e13d/cifar100-10t/uniform/shared/adaml21e-4-vs-sgd1e-4/acc/p}{$<$0.001}
\pndef{e13d/cifar100-10t/uniform/shared/adaml21e-4-vs-sgd1e-4/acc/wins}{0/5}
\pndef{e13d/cifar100-10t/uniform/shared/adaml21e-4-vs-sgd1e-4/probe/ci}{[$-$11.4, $-$4.4]}
\pndef{e13d/cifar100-10t/uniform/shared/adaml21e-4-vs-sgd1e-4/probe/diff}{$-$7.9}
\pndef{e13d/cifar100-10t/uniform/shared/adaml21e-4-vs-sgd1e-4/probe/hw}{3.5}
\pndef{e13d/cifar100-10t/uniform/shared/adaml21e-4-vs-sgd1e-4/probe/n}{5}
\pndef{e13d/cifar100-10t/uniform/shared/adaml21e-4-vs-sgd1e-4/probe/p}{0.003}
\pndef{e13d/cifar100-10t/uniform/shared/adaml21e-4-vs-sgd1e-4/probe/wins}{0/5}
\pndef{e13d/cifar100-10t/uniform/shared/adaml25e-4-vs-adam0/acc/ci}{[$-$14.0, $-$1.5]}
\pndef{e13d/cifar100-10t/uniform/shared/adaml25e-4-vs-adam0/acc/diff}{$-$7.8}
\pndef{e13d/cifar100-10t/uniform/shared/adaml25e-4-vs-adam0/acc/hw}{6.3}
\pndef{e13d/cifar100-10t/uniform/shared/adaml25e-4-vs-adam0/acc/n}{5}
\pndef{e13d/cifar100-10t/uniform/shared/adaml25e-4-vs-adam0/acc/p}{0.027}
\pndef{e13d/cifar100-10t/uniform/shared/adaml25e-4-vs-adam0/acc/wins}{0/5}
\pndef{e13d/cifar100-10t/uniform/shared/adaml25e-4-vs-adam0/probe/ci}{[$-$18.2, $-$15.4]}
\pndef{e13d/cifar100-10t/uniform/shared/adaml25e-4-vs-adam0/probe/diff}{$-$16.8}
\pndef{e13d/cifar100-10t/uniform/shared/adaml25e-4-vs-adam0/probe/hw}{1.4}
\pndef{e13d/cifar100-10t/uniform/shared/adaml25e-4-vs-adam0/probe/n}{5}
\pndef{e13d/cifar100-10t/uniform/shared/adaml25e-4-vs-adam0/probe/p}{$<$0.001}
\pndef{e13d/cifar100-10t/uniform/shared/adaml25e-4-vs-adam0/probe/wins}{0/5}
\pndef{e13d/cifar100-10t/uniform/shared/adaml25e-4-vs-adaml21e-4/acc/ci}{[$-$2.4, $+$3.4]}
\pndef{e13d/cifar100-10t/uniform/shared/adaml25e-4-vs-adaml21e-4/acc/diff}{$+$0.5}
\pndef{e13d/cifar100-10t/uniform/shared/adaml25e-4-vs-adaml21e-4/acc/hw}{2.9}
\pndef{e13d/cifar100-10t/uniform/shared/adaml25e-4-vs-adaml21e-4/acc/n}{5}
\pndef{e13d/cifar100-10t/uniform/shared/adaml25e-4-vs-adaml21e-4/acc/p}{0.658}
\pndef{e13d/cifar100-10t/uniform/shared/adaml25e-4-vs-adaml21e-4/acc/wins}{3/5}
\pndef{e13d/cifar100-10t/uniform/shared/adaml25e-4-vs-adaml21e-4/probe/ci}{[$-$9.8, $-$5.7]}
\pndef{e13d/cifar100-10t/uniform/shared/adaml25e-4-vs-adaml21e-4/probe/diff}{$-$7.7}
\pndef{e13d/cifar100-10t/uniform/shared/adaml25e-4-vs-adaml21e-4/probe/hw}{2.0}
\pndef{e13d/cifar100-10t/uniform/shared/adaml25e-4-vs-adaml21e-4/probe/n}{5}
\pndef{e13d/cifar100-10t/uniform/shared/adaml25e-4-vs-adaml21e-4/probe/p}{$<$0.001}
\pndef{e13d/cifar100-10t/uniform/shared/adaml25e-4-vs-adaml21e-4/probe/wins}{0/5}
\pndef{e13d/cifar100-10t/uniform/shared/adaml25e-4-vs-adamw0.05/acc/ci}{[$-$11.6, $+$0.2]}
\pndef{e13d/cifar100-10t/uniform/shared/adaml25e-4-vs-adamw0.05/acc/diff}{$-$5.7}
\pndef{e13d/cifar100-10t/uniform/shared/adaml25e-4-vs-adamw0.05/acc/hw}{5.9}
\pndef{e13d/cifar100-10t/uniform/shared/adaml25e-4-vs-adamw0.05/acc/n}{5}
\pndef{e13d/cifar100-10t/uniform/shared/adaml25e-4-vs-adamw0.05/acc/p}{0.056}
\pndef{e13d/cifar100-10t/uniform/shared/adaml25e-4-vs-adamw0.05/acc/wins}{1/5}
\pndef{e13d/cifar100-10t/uniform/shared/adaml25e-4-vs-adamw0.05/probe/ci}{[$-$18.5, $-$14.5]}
\pndef{e13d/cifar100-10t/uniform/shared/adaml25e-4-vs-adamw0.05/probe/diff}{$-$16.5}
\pndef{e13d/cifar100-10t/uniform/shared/adaml25e-4-vs-adamw0.05/probe/hw}{2.0}
\pndef{e13d/cifar100-10t/uniform/shared/adaml25e-4-vs-adamw0.05/probe/n}{5}
\pndef{e13d/cifar100-10t/uniform/shared/adaml25e-4-vs-adamw0.05/probe/p}{$<$0.001}
\pndef{e13d/cifar100-10t/uniform/shared/adaml25e-4-vs-adamw0.05/probe/wins}{0/5}
\pndef{e13d/cifar100-10t/uniform/shared/adaml25e-4-vs-sgd1e-4/acc/ci}{[$-$24.9, $-$12.2]}
\pndef{e13d/cifar100-10t/uniform/shared/adaml25e-4-vs-sgd1e-4/acc/diff}{$-$18.6}
\pndef{e13d/cifar100-10t/uniform/shared/adaml25e-4-vs-sgd1e-4/acc/hw}{6.4}
\pndef{e13d/cifar100-10t/uniform/shared/adaml25e-4-vs-sgd1e-4/acc/n}{5}
\pndef{e13d/cifar100-10t/uniform/shared/adaml25e-4-vs-sgd1e-4/acc/p}{0.001}
\pndef{e13d/cifar100-10t/uniform/shared/adaml25e-4-vs-sgd1e-4/acc/wins}{0/5}
\pndef{e13d/cifar100-10t/uniform/shared/adaml25e-4-vs-sgd1e-4/probe/ci}{[$-$17.9, $-$13.4]}
\pndef{e13d/cifar100-10t/uniform/shared/adaml25e-4-vs-sgd1e-4/probe/diff}{$-$15.7}
\pndef{e13d/cifar100-10t/uniform/shared/adaml25e-4-vs-sgd1e-4/probe/hw}{2.2}
\pndef{e13d/cifar100-10t/uniform/shared/adaml25e-4-vs-sgd1e-4/probe/n}{5}
\pndef{e13d/cifar100-10t/uniform/shared/adaml25e-4-vs-sgd1e-4/probe/p}{$<$0.001}
\pndef{e13d/cifar100-10t/uniform/shared/adaml25e-4-vs-sgd1e-4/probe/wins}{0/5}
\pndef{e13d/cifar100-10t/uniform/shared/adamw0.05-vs-adam0/acc/ci}{[$-$4.7, $+$0.6]}
\pndef{e13d/cifar100-10t/uniform/shared/adamw0.05-vs-adam0/acc/diff}{$-$2.1}
\pndef{e13d/cifar100-10t/uniform/shared/adamw0.05-vs-adam0/acc/hw}{2.7}
\pndef{e13d/cifar100-10t/uniform/shared/adamw0.05-vs-adam0/acc/n}{5}
\pndef{e13d/cifar100-10t/uniform/shared/adamw0.05-vs-adam0/acc/p}{0.102}
\pndef{e13d/cifar100-10t/uniform/shared/adamw0.05-vs-adam0/acc/wins}{1/5}
\pndef{e13d/cifar100-10t/uniform/shared/adamw0.05-vs-adam0/probe/ci}{[$-$1.8, $+$1.2]}
\pndef{e13d/cifar100-10t/uniform/shared/adamw0.05-vs-adam0/probe/diff}{$-$0.3}
\pndef{e13d/cifar100-10t/uniform/shared/adamw0.05-vs-adam0/probe/hw}{1.5}
\pndef{e13d/cifar100-10t/uniform/shared/adamw0.05-vs-adam0/probe/n}{5}
\pndef{e13d/cifar100-10t/uniform/shared/adamw0.05-vs-adam0/probe/p}{0.601}
\pndef{e13d/cifar100-10t/uniform/shared/adamw0.05-vs-adam0/probe/wins}{1/5}
\pndef{e13d/cifar100-10t/uniform/shared/adamw0.05-vs-adaml21e-4/acc/ci}{[$+$1.1, $+$11.3]}
\pndef{e13d/cifar100-10t/uniform/shared/adamw0.05-vs-adaml21e-4/acc/diff}{$+$6.2}
\pndef{e13d/cifar100-10t/uniform/shared/adamw0.05-vs-adaml21e-4/acc/hw}{5.1}
\pndef{e13d/cifar100-10t/uniform/shared/adamw0.05-vs-adaml21e-4/acc/n}{5}
\pndef{e13d/cifar100-10t/uniform/shared/adamw0.05-vs-adaml21e-4/acc/p}{0.028}
\pndef{e13d/cifar100-10t/uniform/shared/adamw0.05-vs-adaml21e-4/acc/wins}{5/5}
\pndef{e13d/cifar100-10t/uniform/shared/adamw0.05-vs-adaml21e-4/probe/ci}{[$+$5.3, $+$12.1]}
\pndef{e13d/cifar100-10t/uniform/shared/adamw0.05-vs-adaml21e-4/probe/diff}{$+$8.7}
\pndef{e13d/cifar100-10t/uniform/shared/adamw0.05-vs-adaml21e-4/probe/hw}{3.4}
\pndef{e13d/cifar100-10t/uniform/shared/adamw0.05-vs-adaml21e-4/probe/n}{5}
\pndef{e13d/cifar100-10t/uniform/shared/adamw0.05-vs-adaml21e-4/probe/p}{0.002}
\pndef{e13d/cifar100-10t/uniform/shared/adamw0.05-vs-adaml21e-4/probe/wins}{5/5}
\pndef{e13d/cifar100-10t/uniform/shared/adamw0.05-vs-adaml25e-4/acc/ci}{[$-$0.2, $+$11.6]}
\pndef{e13d/cifar100-10t/uniform/shared/adamw0.05-vs-adaml25e-4/acc/diff}{$+$5.7}
\pndef{e13d/cifar100-10t/uniform/shared/adamw0.05-vs-adaml25e-4/acc/hw}{5.9}
\pndef{e13d/cifar100-10t/uniform/shared/adamw0.05-vs-adaml25e-4/acc/n}{5}
\pndef{e13d/cifar100-10t/uniform/shared/adamw0.05-vs-adaml25e-4/acc/p}{0.056}
\pndef{e13d/cifar100-10t/uniform/shared/adamw0.05-vs-adaml25e-4/acc/wins}{4/5}
\pndef{e13d/cifar100-10t/uniform/shared/adamw0.05-vs-adaml25e-4/probe/ci}{[$+$14.5, $+$18.5]}
\pndef{e13d/cifar100-10t/uniform/shared/adamw0.05-vs-adaml25e-4/probe/diff}{$+$16.5}
\pndef{e13d/cifar100-10t/uniform/shared/adamw0.05-vs-adaml25e-4/probe/hw}{2.0}
\pndef{e13d/cifar100-10t/uniform/shared/adamw0.05-vs-adaml25e-4/probe/n}{5}
\pndef{e13d/cifar100-10t/uniform/shared/adamw0.05-vs-adaml25e-4/probe/p}{$<$0.001}
\pndef{e13d/cifar100-10t/uniform/shared/adamw0.05-vs-adaml25e-4/probe/wins}{5/5}
\pndef{e13d/cifar100-10t/uniform/shared/adamw0.05-vs-sgd1e-4/acc/ci}{[$-$17.0, $-$8.8]}
\pndef{e13d/cifar100-10t/uniform/shared/adamw0.05-vs-sgd1e-4/acc/diff}{$-$12.9}
\pndef{e13d/cifar100-10t/uniform/shared/adamw0.05-vs-sgd1e-4/acc/hw}{4.1}
\pndef{e13d/cifar100-10t/uniform/shared/adamw0.05-vs-sgd1e-4/acc/n}{5}
\pndef{e13d/cifar100-10t/uniform/shared/adamw0.05-vs-sgd1e-4/acc/p}{$<$0.001}
\pndef{e13d/cifar100-10t/uniform/shared/adamw0.05-vs-sgd1e-4/acc/wins}{0/5}
\pndef{e13d/cifar100-10t/uniform/shared/adamw0.05-vs-sgd1e-4/probe/ci}{[$-$0.2, $+$1.8]}
\pndef{e13d/cifar100-10t/uniform/shared/adamw0.05-vs-sgd1e-4/probe/diff}{$+$0.8}
\pndef{e13d/cifar100-10t/uniform/shared/adamw0.05-vs-sgd1e-4/probe/hw}{1.0}
\pndef{e13d/cifar100-10t/uniform/shared/adamw0.05-vs-sgd1e-4/probe/n}{5}
\pndef{e13d/cifar100-10t/uniform/shared/adamw0.05-vs-sgd1e-4/probe/p}{0.087}
\pndef{e13d/cifar100-10t/uniform/shared/adamw0.05-vs-sgd1e-4/probe/wins}{4/5}
\pndef{e13d/cifar100-20t-alr0.0001/er/shared/adaml21e-4-vs-adamw0.05/acc/ci}{[$-$5.6, $-$3.9]}
\pndef{e13d/cifar100-20t-alr0.0001/er/shared/adaml21e-4-vs-adamw0.05/acc/diff}{$-$4.8}
\pndef{e13d/cifar100-20t-alr0.0001/er/shared/adaml21e-4-vs-adamw0.05/acc/hw}{0.8}
\pndef{e13d/cifar100-20t-alr0.0001/er/shared/adaml21e-4-vs-adamw0.05/acc/n}{5}
\pndef{e13d/cifar100-20t-alr0.0001/er/shared/adaml21e-4-vs-adamw0.05/acc/p}{$<$0.001}
\pndef{e13d/cifar100-20t-alr0.0001/er/shared/adaml21e-4-vs-adamw0.05/acc/wins}{0/5}
\pndef{e13d/cifar100-20t-alr0.0001/er/shared/adaml21e-4-vs-adamw0.05/probe/ci}{[$-$3.2, $-$2.1]}
\pndef{e13d/cifar100-20t-alr0.0001/er/shared/adaml21e-4-vs-adamw0.05/probe/diff}{$-$2.6}
\pndef{e13d/cifar100-20t-alr0.0001/er/shared/adaml21e-4-vs-adamw0.05/probe/hw}{0.5}
\pndef{e13d/cifar100-20t-alr0.0001/er/shared/adaml21e-4-vs-adamw0.05/probe/n}{5}
\pndef{e13d/cifar100-20t-alr0.0001/er/shared/adaml21e-4-vs-adamw0.05/probe/p}{$<$0.001}
\pndef{e13d/cifar100-20t-alr0.0001/er/shared/adaml21e-4-vs-adamw0.05/probe/wins}{0/5}
\pndef{e13d/cifar100-20t-alr0.0001/er/shared/adamw0.05-vs-adaml21e-4/acc/ci}{[$+$3.9, $+$5.6]}
\pndef{e13d/cifar100-20t-alr0.0001/er/shared/adamw0.05-vs-adaml21e-4/acc/diff}{$+$4.8}
\pndef{e13d/cifar100-20t-alr0.0001/er/shared/adamw0.05-vs-adaml21e-4/acc/hw}{0.8}
\pndef{e13d/cifar100-20t-alr0.0001/er/shared/adamw0.05-vs-adaml21e-4/acc/n}{5}
\pndef{e13d/cifar100-20t-alr0.0001/er/shared/adamw0.05-vs-adaml21e-4/acc/p}{$<$0.001}
\pndef{e13d/cifar100-20t-alr0.0001/er/shared/adamw0.05-vs-adaml21e-4/acc/wins}{5/5}
\pndef{e13d/cifar100-20t-alr0.0001/er/shared/adamw0.05-vs-adaml21e-4/probe/ci}{[$+$2.1, $+$3.2]}
\pndef{e13d/cifar100-20t-alr0.0001/er/shared/adamw0.05-vs-adaml21e-4/probe/diff}{$+$2.6}
\pndef{e13d/cifar100-20t-alr0.0001/er/shared/adamw0.05-vs-adaml21e-4/probe/hw}{0.5}
\pndef{e13d/cifar100-20t-alr0.0001/er/shared/adamw0.05-vs-adaml21e-4/probe/n}{5}
\pndef{e13d/cifar100-20t-alr0.0001/er/shared/adamw0.05-vs-adaml21e-4/probe/p}{$<$0.001}
\pndef{e13d/cifar100-20t-alr0.0001/er/shared/adamw0.05-vs-adaml21e-4/probe/wins}{5/5}
\pndef{e13d/cifar100-20t-alr0.0001/lwf/shared/adaml21e-4-vs-adamw0.05/acc/ci}{[$-$22.3, $-$18.0]}
\pndef{e13d/cifar100-20t-alr0.0001/lwf/shared/adaml21e-4-vs-adamw0.05/acc/diff}{$-$20.2}
\pndef{e13d/cifar100-20t-alr0.0001/lwf/shared/adaml21e-4-vs-adamw0.05/acc/hw}{2.2}
\pndef{e13d/cifar100-20t-alr0.0001/lwf/shared/adaml21e-4-vs-adamw0.05/acc/n}{5}
\pndef{e13d/cifar100-20t-alr0.0001/lwf/shared/adaml21e-4-vs-adamw0.05/acc/p}{$<$0.001}
\pndef{e13d/cifar100-20t-alr0.0001/lwf/shared/adaml21e-4-vs-adamw0.05/acc/wins}{0/5}
\pndef{e13d/cifar100-20t-alr0.0001/lwf/shared/adaml21e-4-vs-adamw0.05/probe/ci}{[$-$1.8, $-$0.8]}
\pndef{e13d/cifar100-20t-alr0.0001/lwf/shared/adaml21e-4-vs-adamw0.05/probe/diff}{$-$1.3}
\pndef{e13d/cifar100-20t-alr0.0001/lwf/shared/adaml21e-4-vs-adamw0.05/probe/hw}{0.5}
\pndef{e13d/cifar100-20t-alr0.0001/lwf/shared/adaml21e-4-vs-adamw0.05/probe/n}{5}
\pndef{e13d/cifar100-20t-alr0.0001/lwf/shared/adaml21e-4-vs-adamw0.05/probe/p}{0.002}
\pndef{e13d/cifar100-20t-alr0.0001/lwf/shared/adaml21e-4-vs-adamw0.05/probe/wins}{0/5}
\pndef{e13d/cifar100-20t-alr0.0001/lwf/shared/adamw0.05-vs-adaml21e-4/acc/ci}{[$+$18.0, $+$22.3]}
\pndef{e13d/cifar100-20t-alr0.0001/lwf/shared/adamw0.05-vs-adaml21e-4/acc/diff}{$+$20.2}
\pndef{e13d/cifar100-20t-alr0.0001/lwf/shared/adamw0.05-vs-adaml21e-4/acc/hw}{2.2}
\pndef{e13d/cifar100-20t-alr0.0001/lwf/shared/adamw0.05-vs-adaml21e-4/acc/n}{5}
\pndef{e13d/cifar100-20t-alr0.0001/lwf/shared/adamw0.05-vs-adaml21e-4/acc/p}{$<$0.001}
\pndef{e13d/cifar100-20t-alr0.0001/lwf/shared/adamw0.05-vs-adaml21e-4/acc/wins}{5/5}
\pndef{e13d/cifar100-20t-alr0.0001/lwf/shared/adamw0.05-vs-adaml21e-4/probe/ci}{[$+$0.8, $+$1.8]}
\pndef{e13d/cifar100-20t-alr0.0001/lwf/shared/adamw0.05-vs-adaml21e-4/probe/diff}{$+$1.3}
\pndef{e13d/cifar100-20t-alr0.0001/lwf/shared/adamw0.05-vs-adaml21e-4/probe/hw}{0.5}
\pndef{e13d/cifar100-20t-alr0.0001/lwf/shared/adamw0.05-vs-adaml21e-4/probe/n}{5}
\pndef{e13d/cifar100-20t-alr0.0001/lwf/shared/adamw0.05-vs-adaml21e-4/probe/p}{0.002}
\pndef{e13d/cifar100-20t-alr0.0001/lwf/shared/adamw0.05-vs-adaml21e-4/probe/wins}{5/5}
\pndef{e13d/cifar100-20t-alr0.0001/uniform/shared/adaml21e-4-vs-adamw0.05/acc/ci}{[$-$5.5, $-$3.3]}
\pndef{e13d/cifar100-20t-alr0.0001/uniform/shared/adaml21e-4-vs-adamw0.05/acc/diff}{$-$4.4}
\pndef{e13d/cifar100-20t-alr0.0001/uniform/shared/adaml21e-4-vs-adamw0.05/acc/hw}{1.1}
\pndef{e13d/cifar100-20t-alr0.0001/uniform/shared/adaml21e-4-vs-adamw0.05/acc/n}{5}
\pndef{e13d/cifar100-20t-alr0.0001/uniform/shared/adaml21e-4-vs-adamw0.05/acc/p}{$<$0.001}
\pndef{e13d/cifar100-20t-alr0.0001/uniform/shared/adaml21e-4-vs-adamw0.05/acc/wins}{0/5}
\pndef{e13d/cifar100-20t-alr0.0001/uniform/shared/adaml21e-4-vs-adamw0.05/probe/ci}{[$-$0.9, $+$0.9]}
\pndef{e13d/cifar100-20t-alr0.0001/uniform/shared/adaml21e-4-vs-adamw0.05/probe/diff}{0.0}
\pndef{e13d/cifar100-20t-alr0.0001/uniform/shared/adaml21e-4-vs-adamw0.05/probe/hw}{0.9}
\pndef{e13d/cifar100-20t-alr0.0001/uniform/shared/adaml21e-4-vs-adamw0.05/probe/n}{5}
\pndef{e13d/cifar100-20t-alr0.0001/uniform/shared/adaml21e-4-vs-adamw0.05/probe/p}{0.964}
\pndef{e13d/cifar100-20t-alr0.0001/uniform/shared/adaml21e-4-vs-adamw0.05/probe/wins}{2/5}
\pndef{e13d/cifar100-20t-alr0.0001/uniform/shared/adamw0.05-vs-adaml21e-4/acc/ci}{[$+$3.3, $+$5.5]}
\pndef{e13d/cifar100-20t-alr0.0001/uniform/shared/adamw0.05-vs-adaml21e-4/acc/diff}{$+$4.4}
\pndef{e13d/cifar100-20t-alr0.0001/uniform/shared/adamw0.05-vs-adaml21e-4/acc/hw}{1.1}
\pndef{e13d/cifar100-20t-alr0.0001/uniform/shared/adamw0.05-vs-adaml21e-4/acc/n}{5}
\pndef{e13d/cifar100-20t-alr0.0001/uniform/shared/adamw0.05-vs-adaml21e-4/acc/p}{$<$0.001}
\pndef{e13d/cifar100-20t-alr0.0001/uniform/shared/adamw0.05-vs-adaml21e-4/acc/wins}{5/5}
\pndef{e13d/cifar100-20t-alr0.0001/uniform/shared/adamw0.05-vs-adaml21e-4/probe/ci}{[$-$0.9, $+$0.9]}
\pndef{e13d/cifar100-20t-alr0.0001/uniform/shared/adamw0.05-vs-adaml21e-4/probe/diff}{0.0}
\pndef{e13d/cifar100-20t-alr0.0001/uniform/shared/adamw0.05-vs-adaml21e-4/probe/hw}{0.9}
\pndef{e13d/cifar100-20t-alr0.0001/uniform/shared/adamw0.05-vs-adaml21e-4/probe/n}{5}
\pndef{e13d/cifar100-20t-alr0.0001/uniform/shared/adamw0.05-vs-adaml21e-4/probe/p}{0.964}
\pndef{e13d/cifar100-20t-alr0.0001/uniform/shared/adamw0.05-vs-adaml21e-4/probe/wins}{3/5}
\pndef{e13d/cifar100-20t-alr0.0003/er/shared/adaml21e-4-vs-adamw0.05/acc/ci}{[$-$4.3, $-$3.2]}
\pndef{e13d/cifar100-20t-alr0.0003/er/shared/adaml21e-4-vs-adamw0.05/acc/diff}{$-$3.7}
\pndef{e13d/cifar100-20t-alr0.0003/er/shared/adaml21e-4-vs-adamw0.05/acc/hw}{0.5}
\pndef{e13d/cifar100-20t-alr0.0003/er/shared/adaml21e-4-vs-adamw0.05/acc/n}{5}
\pndef{e13d/cifar100-20t-alr0.0003/er/shared/adaml21e-4-vs-adamw0.05/acc/p}{$<$0.001}
\pndef{e13d/cifar100-20t-alr0.0003/er/shared/adaml21e-4-vs-adamw0.05/acc/wins}{0/5}
\pndef{e13d/cifar100-20t-alr0.0003/er/shared/adaml21e-4-vs-adamw0.05/probe/ci}{[$-$2.9, $-$1.8]}
\pndef{e13d/cifar100-20t-alr0.0003/er/shared/adaml21e-4-vs-adamw0.05/probe/diff}{$-$2.3}
\pndef{e13d/cifar100-20t-alr0.0003/er/shared/adaml21e-4-vs-adamw0.05/probe/hw}{0.5}
\pndef{e13d/cifar100-20t-alr0.0003/er/shared/adaml21e-4-vs-adamw0.05/probe/n}{5}
\pndef{e13d/cifar100-20t-alr0.0003/er/shared/adaml21e-4-vs-adamw0.05/probe/p}{$<$0.001}
\pndef{e13d/cifar100-20t-alr0.0003/er/shared/adaml21e-4-vs-adamw0.05/probe/wins}{0/5}
\pndef{e13d/cifar100-20t-alr0.0003/er/shared/adamw0.05-vs-adaml21e-4/acc/ci}{[$+$3.2, $+$4.3]}
\pndef{e13d/cifar100-20t-alr0.0003/er/shared/adamw0.05-vs-adaml21e-4/acc/diff}{$+$3.7}
\pndef{e13d/cifar100-20t-alr0.0003/er/shared/adamw0.05-vs-adaml21e-4/acc/hw}{0.5}
\pndef{e13d/cifar100-20t-alr0.0003/er/shared/adamw0.05-vs-adaml21e-4/acc/n}{5}
\pndef{e13d/cifar100-20t-alr0.0003/er/shared/adamw0.05-vs-adaml21e-4/acc/p}{$<$0.001}
\pndef{e13d/cifar100-20t-alr0.0003/er/shared/adamw0.05-vs-adaml21e-4/acc/wins}{5/5}
\pndef{e13d/cifar100-20t-alr0.0003/er/shared/adamw0.05-vs-adaml21e-4/probe/ci}{[$+$1.8, $+$2.9]}
\pndef{e13d/cifar100-20t-alr0.0003/er/shared/adamw0.05-vs-adaml21e-4/probe/diff}{$+$2.3}
\pndef{e13d/cifar100-20t-alr0.0003/er/shared/adamw0.05-vs-adaml21e-4/probe/hw}{0.5}
\pndef{e13d/cifar100-20t-alr0.0003/er/shared/adamw0.05-vs-adaml21e-4/probe/n}{5}
\pndef{e13d/cifar100-20t-alr0.0003/er/shared/adamw0.05-vs-adaml21e-4/probe/p}{$<$0.001}
\pndef{e13d/cifar100-20t-alr0.0003/er/shared/adamw0.05-vs-adaml21e-4/probe/wins}{5/5}
\pndef{e13d/cifar100-20t-alr0.0003/lwf/shared/adaml21e-4-vs-adamw0.05/acc/ci}{[$-$21.3, $-$14.3]}
\pndef{e13d/cifar100-20t-alr0.0003/lwf/shared/adaml21e-4-vs-adamw0.05/acc/diff}{$-$17.8}
\pndef{e13d/cifar100-20t-alr0.0003/lwf/shared/adaml21e-4-vs-adamw0.05/acc/hw}{3.5}
\pndef{e13d/cifar100-20t-alr0.0003/lwf/shared/adaml21e-4-vs-adamw0.05/acc/n}{5}
\pndef{e13d/cifar100-20t-alr0.0003/lwf/shared/adaml21e-4-vs-adamw0.05/acc/p}{$<$0.001}
\pndef{e13d/cifar100-20t-alr0.0003/lwf/shared/adaml21e-4-vs-adamw0.05/acc/wins}{0/5}
\pndef{e13d/cifar100-20t-alr0.0003/lwf/shared/adaml21e-4-vs-adamw0.05/probe/ci}{[$-$3.5, $-$2.6]}
\pndef{e13d/cifar100-20t-alr0.0003/lwf/shared/adaml21e-4-vs-adamw0.05/probe/diff}{$-$3.1}
\pndef{e13d/cifar100-20t-alr0.0003/lwf/shared/adaml21e-4-vs-adamw0.05/probe/hw}{0.4}
\pndef{e13d/cifar100-20t-alr0.0003/lwf/shared/adaml21e-4-vs-adamw0.05/probe/n}{5}
\pndef{e13d/cifar100-20t-alr0.0003/lwf/shared/adaml21e-4-vs-adamw0.05/probe/p}{$<$0.001}
\pndef{e13d/cifar100-20t-alr0.0003/lwf/shared/adaml21e-4-vs-adamw0.05/probe/wins}{0/5}
\pndef{e13d/cifar100-20t-alr0.0003/lwf/shared/adamw0.05-vs-adaml21e-4/acc/ci}{[$+$14.3, $+$21.3]}
\pndef{e13d/cifar100-20t-alr0.0003/lwf/shared/adamw0.05-vs-adaml21e-4/acc/diff}{$+$17.8}
\pndef{e13d/cifar100-20t-alr0.0003/lwf/shared/adamw0.05-vs-adaml21e-4/acc/hw}{3.5}
\pndef{e13d/cifar100-20t-alr0.0003/lwf/shared/adamw0.05-vs-adaml21e-4/acc/n}{5}
\pndef{e13d/cifar100-20t-alr0.0003/lwf/shared/adamw0.05-vs-adaml21e-4/acc/p}{$<$0.001}
\pndef{e13d/cifar100-20t-alr0.0003/lwf/shared/adamw0.05-vs-adaml21e-4/acc/wins}{5/5}
\pndef{e13d/cifar100-20t-alr0.0003/lwf/shared/adamw0.05-vs-adaml21e-4/probe/ci}{[$+$2.6, $+$3.5]}
\pndef{e13d/cifar100-20t-alr0.0003/lwf/shared/adamw0.05-vs-adaml21e-4/probe/diff}{$+$3.1}
\pndef{e13d/cifar100-20t-alr0.0003/lwf/shared/adamw0.05-vs-adaml21e-4/probe/hw}{0.4}
\pndef{e13d/cifar100-20t-alr0.0003/lwf/shared/adamw0.05-vs-adaml21e-4/probe/n}{5}
\pndef{e13d/cifar100-20t-alr0.0003/lwf/shared/adamw0.05-vs-adaml21e-4/probe/p}{$<$0.001}
\pndef{e13d/cifar100-20t-alr0.0003/lwf/shared/adamw0.05-vs-adaml21e-4/probe/wins}{5/5}
\pndef{e13d/cifar100-20t-alr0.0003/uniform/shared/adaml21e-4-vs-adamw0.05/acc/ci}{[$-$5.0, $-$1.8]}
\pndef{e13d/cifar100-20t-alr0.0003/uniform/shared/adaml21e-4-vs-adamw0.05/acc/diff}{$-$3.4}
\pndef{e13d/cifar100-20t-alr0.0003/uniform/shared/adaml21e-4-vs-adamw0.05/acc/hw}{1.6}
\pndef{e13d/cifar100-20t-alr0.0003/uniform/shared/adaml21e-4-vs-adamw0.05/acc/n}{5}
\pndef{e13d/cifar100-20t-alr0.0003/uniform/shared/adaml21e-4-vs-adamw0.05/acc/p}{0.004}
\pndef{e13d/cifar100-20t-alr0.0003/uniform/shared/adaml21e-4-vs-adamw0.05/acc/wins}{0/5}
\pndef{e13d/cifar100-20t-alr0.0003/uniform/shared/adaml21e-4-vs-adamw0.05/probe/ci}{[$-$9.7, $-$6.2]}
\pndef{e13d/cifar100-20t-alr0.0003/uniform/shared/adaml21e-4-vs-adamw0.05/probe/diff}{$-$8.0}
\pndef{e13d/cifar100-20t-alr0.0003/uniform/shared/adaml21e-4-vs-adamw0.05/probe/hw}{1.8}
\pndef{e13d/cifar100-20t-alr0.0003/uniform/shared/adaml21e-4-vs-adamw0.05/probe/n}{5}
\pndef{e13d/cifar100-20t-alr0.0003/uniform/shared/adaml21e-4-vs-adamw0.05/probe/p}{$<$0.001}
\pndef{e13d/cifar100-20t-alr0.0003/uniform/shared/adaml21e-4-vs-adamw0.05/probe/wins}{0/5}
\pndef{e13d/cifar100-20t-alr0.0003/uniform/shared/adamw0.05-vs-adaml21e-4/acc/ci}{[$+$1.8, $+$5.0]}
\pndef{e13d/cifar100-20t-alr0.0003/uniform/shared/adamw0.05-vs-adaml21e-4/acc/diff}{$+$3.4}
\pndef{e13d/cifar100-20t-alr0.0003/uniform/shared/adamw0.05-vs-adaml21e-4/acc/hw}{1.6}
\pndef{e13d/cifar100-20t-alr0.0003/uniform/shared/adamw0.05-vs-adaml21e-4/acc/n}{5}
\pndef{e13d/cifar100-20t-alr0.0003/uniform/shared/adamw0.05-vs-adaml21e-4/acc/p}{0.004}
\pndef{e13d/cifar100-20t-alr0.0003/uniform/shared/adamw0.05-vs-adaml21e-4/acc/wins}{5/5}
\pndef{e13d/cifar100-20t-alr0.0003/uniform/shared/adamw0.05-vs-adaml21e-4/probe/ci}{[$+$6.2, $+$9.7]}
\pndef{e13d/cifar100-20t-alr0.0003/uniform/shared/adamw0.05-vs-adaml21e-4/probe/diff}{$+$8.0}
\pndef{e13d/cifar100-20t-alr0.0003/uniform/shared/adamw0.05-vs-adaml21e-4/probe/hw}{1.8}
\pndef{e13d/cifar100-20t-alr0.0003/uniform/shared/adamw0.05-vs-adaml21e-4/probe/n}{5}
\pndef{e13d/cifar100-20t-alr0.0003/uniform/shared/adamw0.05-vs-adaml21e-4/probe/p}{$<$0.001}
\pndef{e13d/cifar100-20t-alr0.0003/uniform/shared/adamw0.05-vs-adaml21e-4/probe/wins}{5/5}
\pndef{e13d/cifar100-20t-alr0.003/er/shared/adaml21e-4-vs-adamw0.05/acc/ci}{[$-$4.5, $-$1.0]}
\pndef{e13d/cifar100-20t-alr0.003/er/shared/adaml21e-4-vs-adamw0.05/acc/diff}{$-$2.7}
\pndef{e13d/cifar100-20t-alr0.003/er/shared/adaml21e-4-vs-adamw0.05/acc/hw}{1.7}
\pndef{e13d/cifar100-20t-alr0.003/er/shared/adaml21e-4-vs-adamw0.05/acc/n}{5}
\pndef{e13d/cifar100-20t-alr0.003/er/shared/adaml21e-4-vs-adamw0.05/acc/p}{0.012}
\pndef{e13d/cifar100-20t-alr0.003/er/shared/adaml21e-4-vs-adamw0.05/acc/wins}{0/5}
\pndef{e13d/cifar100-20t-alr0.003/er/shared/adaml21e-4-vs-adamw0.05/probe/ci}{[$-$3.3, 0.0]}
\pndef{e13d/cifar100-20t-alr0.003/er/shared/adaml21e-4-vs-adamw0.05/probe/diff}{$-$1.7}
\pndef{e13d/cifar100-20t-alr0.003/er/shared/adaml21e-4-vs-adamw0.05/probe/hw}{1.7}
\pndef{e13d/cifar100-20t-alr0.003/er/shared/adaml21e-4-vs-adamw0.05/probe/n}{5}
\pndef{e13d/cifar100-20t-alr0.003/er/shared/adaml21e-4-vs-adamw0.05/probe/p}{0.049}
\pndef{e13d/cifar100-20t-alr0.003/er/shared/adaml21e-4-vs-adamw0.05/probe/wins}{0/5}
\pndef{e13d/cifar100-20t-alr0.003/er/shared/adamw0.05-vs-adaml21e-4/acc/ci}{[$+$1.0, $+$4.5]}
\pndef{e13d/cifar100-20t-alr0.003/er/shared/adamw0.05-vs-adaml21e-4/acc/diff}{$+$2.7}
\pndef{e13d/cifar100-20t-alr0.003/er/shared/adamw0.05-vs-adaml21e-4/acc/hw}{1.7}
\pndef{e13d/cifar100-20t-alr0.003/er/shared/adamw0.05-vs-adaml21e-4/acc/n}{5}
\pndef{e13d/cifar100-20t-alr0.003/er/shared/adamw0.05-vs-adaml21e-4/acc/p}{0.012}
\pndef{e13d/cifar100-20t-alr0.003/er/shared/adamw0.05-vs-adaml21e-4/acc/wins}{5/5}
\pndef{e13d/cifar100-20t-alr0.003/er/shared/adamw0.05-vs-adaml21e-4/probe/ci}{[0.0, $+$3.3]}
\pndef{e13d/cifar100-20t-alr0.003/er/shared/adamw0.05-vs-adaml21e-4/probe/diff}{$+$1.7}
\pndef{e13d/cifar100-20t-alr0.003/er/shared/adamw0.05-vs-adaml21e-4/probe/hw}{1.7}
\pndef{e13d/cifar100-20t-alr0.003/er/shared/adamw0.05-vs-adaml21e-4/probe/n}{5}
\pndef{e13d/cifar100-20t-alr0.003/er/shared/adamw0.05-vs-adaml21e-4/probe/p}{0.049}
\pndef{e13d/cifar100-20t-alr0.003/er/shared/adamw0.05-vs-adaml21e-4/probe/wins}{5/5}
\pndef{e13d/cifar100-20t-alr0.003/lwf/shared/adaml21e-4-vs-adamw0.05/acc/ci}{[$-$15.4, $-$8.4]}
\pndef{e13d/cifar100-20t-alr0.003/lwf/shared/adaml21e-4-vs-adamw0.05/acc/diff}{$-$11.9}
\pndef{e13d/cifar100-20t-alr0.003/lwf/shared/adaml21e-4-vs-adamw0.05/acc/hw}{3.5}
\pndef{e13d/cifar100-20t-alr0.003/lwf/shared/adaml21e-4-vs-adamw0.05/acc/n}{5}
\pndef{e13d/cifar100-20t-alr0.003/lwf/shared/adaml21e-4-vs-adamw0.05/acc/p}{$<$0.001}
\pndef{e13d/cifar100-20t-alr0.003/lwf/shared/adaml21e-4-vs-adamw0.05/acc/wins}{0/5}
\pndef{e13d/cifar100-20t-alr0.003/lwf/shared/adaml21e-4-vs-adamw0.05/probe/ci}{[$-$3.5, $-$1.3]}
\pndef{e13d/cifar100-20t-alr0.003/lwf/shared/adaml21e-4-vs-adamw0.05/probe/diff}{$-$2.4}
\pndef{e13d/cifar100-20t-alr0.003/lwf/shared/adaml21e-4-vs-adamw0.05/probe/hw}{1.1}
\pndef{e13d/cifar100-20t-alr0.003/lwf/shared/adaml21e-4-vs-adamw0.05/probe/n}{5}
\pndef{e13d/cifar100-20t-alr0.003/lwf/shared/adaml21e-4-vs-adamw0.05/probe/p}{0.004}
\pndef{e13d/cifar100-20t-alr0.003/lwf/shared/adaml21e-4-vs-adamw0.05/probe/wins}{0/5}
\pndef{e13d/cifar100-20t-alr0.003/lwf/shared/adamw0.05-vs-adaml21e-4/acc/ci}{[$+$8.4, $+$15.4]}
\pndef{e13d/cifar100-20t-alr0.003/lwf/shared/adamw0.05-vs-adaml21e-4/acc/diff}{$+$11.9}
\pndef{e13d/cifar100-20t-alr0.003/lwf/shared/adamw0.05-vs-adaml21e-4/acc/hw}{3.5}
\pndef{e13d/cifar100-20t-alr0.003/lwf/shared/adamw0.05-vs-adaml21e-4/acc/n}{5}
\pndef{e13d/cifar100-20t-alr0.003/lwf/shared/adamw0.05-vs-adaml21e-4/acc/p}{$<$0.001}
\pndef{e13d/cifar100-20t-alr0.003/lwf/shared/adamw0.05-vs-adaml21e-4/acc/wins}{5/5}
\pndef{e13d/cifar100-20t-alr0.003/lwf/shared/adamw0.05-vs-adaml21e-4/probe/ci}{[$+$1.3, $+$3.5]}
\pndef{e13d/cifar100-20t-alr0.003/lwf/shared/adamw0.05-vs-adaml21e-4/probe/diff}{$+$2.4}
\pndef{e13d/cifar100-20t-alr0.003/lwf/shared/adamw0.05-vs-adaml21e-4/probe/hw}{1.1}
\pndef{e13d/cifar100-20t-alr0.003/lwf/shared/adamw0.05-vs-adaml21e-4/probe/n}{5}
\pndef{e13d/cifar100-20t-alr0.003/lwf/shared/adamw0.05-vs-adaml21e-4/probe/p}{0.004}
\pndef{e13d/cifar100-20t-alr0.003/lwf/shared/adamw0.05-vs-adaml21e-4/probe/wins}{5/5}
\pndef{e13d/cifar100-20t-alr0.003/uniform/shared/adaml21e-4-vs-adamw0.05/acc/ci}{[$-$14.4, $-$4.3]}
\pndef{e13d/cifar100-20t-alr0.003/uniform/shared/adaml21e-4-vs-adamw0.05/acc/diff}{$-$9.4}
\pndef{e13d/cifar100-20t-alr0.003/uniform/shared/adaml21e-4-vs-adamw0.05/acc/hw}{5.1}
\pndef{e13d/cifar100-20t-alr0.003/uniform/shared/adaml21e-4-vs-adamw0.05/acc/n}{5}
\pndef{e13d/cifar100-20t-alr0.003/uniform/shared/adaml21e-4-vs-adamw0.05/acc/p}{0.007}
\pndef{e13d/cifar100-20t-alr0.003/uniform/shared/adaml21e-4-vs-adamw0.05/acc/wins}{0/5}
\pndef{e13d/cifar100-20t-alr0.003/uniform/shared/adaml21e-4-vs-adamw0.05/probe/ci}{[$-$6.0, $-$3.4]}
\pndef{e13d/cifar100-20t-alr0.003/uniform/shared/adaml21e-4-vs-adamw0.05/probe/diff}{$-$4.7}
\pndef{e13d/cifar100-20t-alr0.003/uniform/shared/adaml21e-4-vs-adamw0.05/probe/hw}{1.3}
\pndef{e13d/cifar100-20t-alr0.003/uniform/shared/adaml21e-4-vs-adamw0.05/probe/n}{5}
\pndef{e13d/cifar100-20t-alr0.003/uniform/shared/adaml21e-4-vs-adamw0.05/probe/p}{$<$0.001}
\pndef{e13d/cifar100-20t-alr0.003/uniform/shared/adaml21e-4-vs-adamw0.05/probe/wins}{0/5}
\pndef{e13d/cifar100-20t-alr0.003/uniform/shared/adamw0.05-vs-adaml21e-4/acc/ci}{[$+$4.3, $+$14.4]}
\pndef{e13d/cifar100-20t-alr0.003/uniform/shared/adamw0.05-vs-adaml21e-4/acc/diff}{$+$9.4}
\pndef{e13d/cifar100-20t-alr0.003/uniform/shared/adamw0.05-vs-adaml21e-4/acc/hw}{5.1}
\pndef{e13d/cifar100-20t-alr0.003/uniform/shared/adamw0.05-vs-adaml21e-4/acc/n}{5}
\pndef{e13d/cifar100-20t-alr0.003/uniform/shared/adamw0.05-vs-adaml21e-4/acc/p}{0.007}
\pndef{e13d/cifar100-20t-alr0.003/uniform/shared/adamw0.05-vs-adaml21e-4/acc/wins}{5/5}
\pndef{e13d/cifar100-20t-alr0.003/uniform/shared/adamw0.05-vs-adaml21e-4/probe/ci}{[$+$3.4, $+$6.0]}
\pndef{e13d/cifar100-20t-alr0.003/uniform/shared/adamw0.05-vs-adaml21e-4/probe/diff}{$+$4.7}
\pndef{e13d/cifar100-20t-alr0.003/uniform/shared/adamw0.05-vs-adaml21e-4/probe/hw}{1.3}
\pndef{e13d/cifar100-20t-alr0.003/uniform/shared/adamw0.05-vs-adaml21e-4/probe/n}{5}
\pndef{e13d/cifar100-20t-alr0.003/uniform/shared/adamw0.05-vs-adaml21e-4/probe/p}{$<$0.001}
\pndef{e13d/cifar100-20t-alr0.003/uniform/shared/adamw0.05-vs-adaml21e-4/probe/wins}{5/5}
\pndef{e13d/cifar100-20t-alr0.01/er/shared/adaml21e-4-vs-adamw0.05/acc/ci}{[$-$4.1, $-$0.1]}
\pndef{e13d/cifar100-20t-alr0.01/er/shared/adaml21e-4-vs-adamw0.05/acc/diff}{$-$2.1}
\pndef{e13d/cifar100-20t-alr0.01/er/shared/adaml21e-4-vs-adamw0.05/acc/hw}{2.0}
\pndef{e13d/cifar100-20t-alr0.01/er/shared/adaml21e-4-vs-adamw0.05/acc/n}{5}
\pndef{e13d/cifar100-20t-alr0.01/er/shared/adaml21e-4-vs-adamw0.05/acc/p}{0.042}
\pndef{e13d/cifar100-20t-alr0.01/er/shared/adaml21e-4-vs-adamw0.05/acc/wins}{1/5}
\pndef{e13d/cifar100-20t-alr0.01/er/shared/adaml21e-4-vs-adamw0.05/probe/ci}{[$-$4.1, $-$1.2]}
\pndef{e13d/cifar100-20t-alr0.01/er/shared/adaml21e-4-vs-adamw0.05/probe/diff}{$-$2.7}
\pndef{e13d/cifar100-20t-alr0.01/er/shared/adaml21e-4-vs-adamw0.05/probe/hw}{1.4}
\pndef{e13d/cifar100-20t-alr0.01/er/shared/adaml21e-4-vs-adamw0.05/probe/n}{5}
\pndef{e13d/cifar100-20t-alr0.01/er/shared/adaml21e-4-vs-adamw0.05/probe/p}{0.007}
\pndef{e13d/cifar100-20t-alr0.01/er/shared/adaml21e-4-vs-adamw0.05/probe/wins}{0/5}
\pndef{e13d/cifar100-20t-alr0.01/er/shared/adamw0.05-vs-adaml21e-4/acc/ci}{[$+$0.1, $+$4.1]}
\pndef{e13d/cifar100-20t-alr0.01/er/shared/adamw0.05-vs-adaml21e-4/acc/diff}{$+$2.1}
\pndef{e13d/cifar100-20t-alr0.01/er/shared/adamw0.05-vs-adaml21e-4/acc/hw}{2.0}
\pndef{e13d/cifar100-20t-alr0.01/er/shared/adamw0.05-vs-adaml21e-4/acc/n}{5}
\pndef{e13d/cifar100-20t-alr0.01/er/shared/adamw0.05-vs-adaml21e-4/acc/p}{0.042}
\pndef{e13d/cifar100-20t-alr0.01/er/shared/adamw0.05-vs-adaml21e-4/acc/wins}{4/5}
\pndef{e13d/cifar100-20t-alr0.01/er/shared/adamw0.05-vs-adaml21e-4/probe/ci}{[$+$1.2, $+$4.1]}
\pndef{e13d/cifar100-20t-alr0.01/er/shared/adamw0.05-vs-adaml21e-4/probe/diff}{$+$2.7}
\pndef{e13d/cifar100-20t-alr0.01/er/shared/adamw0.05-vs-adaml21e-4/probe/hw}{1.4}
\pndef{e13d/cifar100-20t-alr0.01/er/shared/adamw0.05-vs-adaml21e-4/probe/n}{5}
\pndef{e13d/cifar100-20t-alr0.01/er/shared/adamw0.05-vs-adaml21e-4/probe/p}{0.007}
\pndef{e13d/cifar100-20t-alr0.01/er/shared/adamw0.05-vs-adaml21e-4/probe/wins}{5/5}
\pndef{e13d/cifar100-20t-alr0.01/lwf/shared/adaml21e-4-vs-adamw0.05/acc/ci}{[$-$12.2, $-$8.6]}
\pndef{e13d/cifar100-20t-alr0.01/lwf/shared/adaml21e-4-vs-adamw0.05/acc/diff}{$-$10.4}
\pndef{e13d/cifar100-20t-alr0.01/lwf/shared/adaml21e-4-vs-adamw0.05/acc/hw}{1.8}
\pndef{e13d/cifar100-20t-alr0.01/lwf/shared/adaml21e-4-vs-adamw0.05/acc/n}{5}
\pndef{e13d/cifar100-20t-alr0.01/lwf/shared/adaml21e-4-vs-adamw0.05/acc/p}{$<$0.001}
\pndef{e13d/cifar100-20t-alr0.01/lwf/shared/adaml21e-4-vs-adamw0.05/acc/wins}{0/5}
\pndef{e13d/cifar100-20t-alr0.01/lwf/shared/adaml21e-4-vs-adamw0.05/probe/ci}{[$-$4.4, $-$1.1]}
\pndef{e13d/cifar100-20t-alr0.01/lwf/shared/adaml21e-4-vs-adamw0.05/probe/diff}{$-$2.8}
\pndef{e13d/cifar100-20t-alr0.01/lwf/shared/adaml21e-4-vs-adamw0.05/probe/hw}{1.7}
\pndef{e13d/cifar100-20t-alr0.01/lwf/shared/adaml21e-4-vs-adamw0.05/probe/n}{5}
\pndef{e13d/cifar100-20t-alr0.01/lwf/shared/adaml21e-4-vs-adamw0.05/probe/p}{0.009}
\pndef{e13d/cifar100-20t-alr0.01/lwf/shared/adaml21e-4-vs-adamw0.05/probe/wins}{0/5}
\pndef{e13d/cifar100-20t-alr0.01/lwf/shared/adamw0.05-vs-adaml21e-4/acc/ci}{[$+$8.6, $+$12.2]}
\pndef{e13d/cifar100-20t-alr0.01/lwf/shared/adamw0.05-vs-adaml21e-4/acc/diff}{$+$10.4}
\pndef{e13d/cifar100-20t-alr0.01/lwf/shared/adamw0.05-vs-adaml21e-4/acc/hw}{1.8}
\pndef{e13d/cifar100-20t-alr0.01/lwf/shared/adamw0.05-vs-adaml21e-4/acc/n}{5}
\pndef{e13d/cifar100-20t-alr0.01/lwf/shared/adamw0.05-vs-adaml21e-4/acc/p}{$<$0.001}
\pndef{e13d/cifar100-20t-alr0.01/lwf/shared/adamw0.05-vs-adaml21e-4/acc/wins}{5/5}
\pndef{e13d/cifar100-20t-alr0.01/lwf/shared/adamw0.05-vs-adaml21e-4/probe/ci}{[$+$1.1, $+$4.4]}
\pndef{e13d/cifar100-20t-alr0.01/lwf/shared/adamw0.05-vs-adaml21e-4/probe/diff}{$+$2.8}
\pndef{e13d/cifar100-20t-alr0.01/lwf/shared/adamw0.05-vs-adaml21e-4/probe/hw}{1.7}
\pndef{e13d/cifar100-20t-alr0.01/lwf/shared/adamw0.05-vs-adaml21e-4/probe/n}{5}
\pndef{e13d/cifar100-20t-alr0.01/lwf/shared/adamw0.05-vs-adaml21e-4/probe/p}{0.009}
\pndef{e13d/cifar100-20t-alr0.01/lwf/shared/adamw0.05-vs-adaml21e-4/probe/wins}{5/5}
\pndef{e13d/cifar100-20t-alr0.01/uniform/shared/adaml21e-4-vs-adamw0.05/acc/ci}{[$-$12.6, $-$5.6]}
\pndef{e13d/cifar100-20t-alr0.01/uniform/shared/adaml21e-4-vs-adamw0.05/acc/diff}{$-$9.1}
\pndef{e13d/cifar100-20t-alr0.01/uniform/shared/adaml21e-4-vs-adamw0.05/acc/hw}{3.5}
\pndef{e13d/cifar100-20t-alr0.01/uniform/shared/adaml21e-4-vs-adamw0.05/acc/n}{5}
\pndef{e13d/cifar100-20t-alr0.01/uniform/shared/adaml21e-4-vs-adamw0.05/acc/p}{0.002}
\pndef{e13d/cifar100-20t-alr0.01/uniform/shared/adaml21e-4-vs-adamw0.05/acc/wins}{0/5}
\pndef{e13d/cifar100-20t-alr0.01/uniform/shared/adaml21e-4-vs-adamw0.05/probe/ci}{[$-$5.7, $-$0.6]}
\pndef{e13d/cifar100-20t-alr0.01/uniform/shared/adaml21e-4-vs-adamw0.05/probe/diff}{$-$3.2}
\pndef{e13d/cifar100-20t-alr0.01/uniform/shared/adaml21e-4-vs-adamw0.05/probe/hw}{2.5}
\pndef{e13d/cifar100-20t-alr0.01/uniform/shared/adaml21e-4-vs-adamw0.05/probe/n}{5}
\pndef{e13d/cifar100-20t-alr0.01/uniform/shared/adaml21e-4-vs-adamw0.05/probe/p}{0.026}
\pndef{e13d/cifar100-20t-alr0.01/uniform/shared/adaml21e-4-vs-adamw0.05/probe/wins}{0/5}
\pndef{e13d/cifar100-20t-alr0.01/uniform/shared/adamw0.05-vs-adaml21e-4/acc/ci}{[$+$5.6, $+$12.6]}
\pndef{e13d/cifar100-20t-alr0.01/uniform/shared/adamw0.05-vs-adaml21e-4/acc/diff}{$+$9.1}
\pndef{e13d/cifar100-20t-alr0.01/uniform/shared/adamw0.05-vs-adaml21e-4/acc/hw}{3.5}
\pndef{e13d/cifar100-20t-alr0.01/uniform/shared/adamw0.05-vs-adaml21e-4/acc/n}{5}
\pndef{e13d/cifar100-20t-alr0.01/uniform/shared/adamw0.05-vs-adaml21e-4/acc/p}{0.002}
\pndef{e13d/cifar100-20t-alr0.01/uniform/shared/adamw0.05-vs-adaml21e-4/acc/wins}{5/5}
\pndef{e13d/cifar100-20t-alr0.01/uniform/shared/adamw0.05-vs-adaml21e-4/probe/ci}{[$+$0.6, $+$5.7]}
\pndef{e13d/cifar100-20t-alr0.01/uniform/shared/adamw0.05-vs-adaml21e-4/probe/diff}{$+$3.2}
\pndef{e13d/cifar100-20t-alr0.01/uniform/shared/adamw0.05-vs-adaml21e-4/probe/hw}{2.5}
\pndef{e13d/cifar100-20t-alr0.01/uniform/shared/adamw0.05-vs-adaml21e-4/probe/n}{5}
\pndef{e13d/cifar100-20t-alr0.01/uniform/shared/adamw0.05-vs-adaml21e-4/probe/p}{0.026}
\pndef{e13d/cifar100-20t-alr0.01/uniform/shared/adamw0.05-vs-adaml21e-4/probe/wins}{5/5}
\pndef{e13d/cifar100-20t-keep/er/shared/adaml21e-4-vs-adam0/acc/ci}{[$-$2.8, $-$1.2]}
\pndef{e13d/cifar100-20t-keep/er/shared/adaml21e-4-vs-adam0/acc/diff}{$-$2.0}
\pndef{e13d/cifar100-20t-keep/er/shared/adaml21e-4-vs-adam0/acc/hw}{0.8}
\pndef{e13d/cifar100-20t-keep/er/shared/adaml21e-4-vs-adam0/acc/n}{10}
\pndef{e13d/cifar100-20t-keep/er/shared/adaml21e-4-vs-adam0/acc/p}{$<$0.001}
\pndef{e13d/cifar100-20t-keep/er/shared/adaml21e-4-vs-adam0/acc/wins}{0/10}
\pndef{e13d/cifar100-20t-keep/er/shared/adaml21e-4-vs-adam0/probe/ci}{[$-$1.8, $-$0.8]}
\pndef{e13d/cifar100-20t-keep/er/shared/adaml21e-4-vs-adam0/probe/diff}{$-$1.3}
\pndef{e13d/cifar100-20t-keep/er/shared/adaml21e-4-vs-adam0/probe/hw}{0.5}
\pndef{e13d/cifar100-20t-keep/er/shared/adaml21e-4-vs-adam0/probe/n}{10}
\pndef{e13d/cifar100-20t-keep/er/shared/adaml21e-4-vs-adam0/probe/p}{$<$0.001}
\pndef{e13d/cifar100-20t-keep/er/shared/adaml21e-4-vs-adam0/probe/wins}{0/10}
\pndef{e13d/cifar100-20t-keep/er/shared/adaml21e-4-vs-adamw0.05/acc/ci}{[$-$2.7, $-$1.3]}
\pndef{e13d/cifar100-20t-keep/er/shared/adaml21e-4-vs-adamw0.05/acc/diff}{$-$2.0}
\pndef{e13d/cifar100-20t-keep/er/shared/adaml21e-4-vs-adamw0.05/acc/hw}{0.7}
\pndef{e13d/cifar100-20t-keep/er/shared/adaml21e-4-vs-adamw0.05/acc/n}{10}
\pndef{e13d/cifar100-20t-keep/er/shared/adaml21e-4-vs-adamw0.05/acc/p}{$<$0.001}
\pndef{e13d/cifar100-20t-keep/er/shared/adaml21e-4-vs-adamw0.05/acc/wins}{0/10}
\pndef{e13d/cifar100-20t-keep/er/shared/adaml21e-4-vs-adamw0.05/probe/ci}{[$-$1.7, $-$0.6]}
\pndef{e13d/cifar100-20t-keep/er/shared/adaml21e-4-vs-adamw0.05/probe/diff}{$-$1.2}
\pndef{e13d/cifar100-20t-keep/er/shared/adaml21e-4-vs-adamw0.05/probe/hw}{0.5}
\pndef{e13d/cifar100-20t-keep/er/shared/adaml21e-4-vs-adamw0.05/probe/n}{10}
\pndef{e13d/cifar100-20t-keep/er/shared/adaml21e-4-vs-adamw0.05/probe/p}{$<$0.001}
\pndef{e13d/cifar100-20t-keep/er/shared/adaml21e-4-vs-adamw0.05/probe/wins}{1/10}
\pndef{e13d/cifar100-20t-keep/er/shared/adamw0.05-vs-adam0/acc/ci}{[$-$0.2, $+$0.3]}
\pndef{e13d/cifar100-20t-keep/er/shared/adamw0.05-vs-adam0/acc/diff}{0.0}
\pndef{e13d/cifar100-20t-keep/er/shared/adamw0.05-vs-adam0/acc/hw}{0.3}
\pndef{e13d/cifar100-20t-keep/er/shared/adamw0.05-vs-adam0/acc/n}{10}
\pndef{e13d/cifar100-20t-keep/er/shared/adamw0.05-vs-adam0/acc/p}{0.979}
\pndef{e13d/cifar100-20t-keep/er/shared/adamw0.05-vs-adam0/acc/wins}{4/10}
\pndef{e13d/cifar100-20t-keep/er/shared/adamw0.05-vs-adam0/probe/ci}{[$-$0.4, 0.0]}
\pndef{e13d/cifar100-20t-keep/er/shared/adamw0.05-vs-adam0/probe/diff}{$-$0.2}
\pndef{e13d/cifar100-20t-keep/er/shared/adamw0.05-vs-adam0/probe/hw}{0.2}
\pndef{e13d/cifar100-20t-keep/er/shared/adamw0.05-vs-adam0/probe/n}{10}
\pndef{e13d/cifar100-20t-keep/er/shared/adamw0.05-vs-adam0/probe/p}{0.080}
\pndef{e13d/cifar100-20t-keep/er/shared/adamw0.05-vs-adam0/probe/wins}{3/10}
\pndef{e13d/cifar100-20t-keep/er/shared/adamw0.05-vs-adaml21e-4/acc/ci}{[$+$1.3, $+$2.7]}
\pndef{e13d/cifar100-20t-keep/er/shared/adamw0.05-vs-adaml21e-4/acc/diff}{$+$2.0}
\pndef{e13d/cifar100-20t-keep/er/shared/adamw0.05-vs-adaml21e-4/acc/hw}{0.7}
\pndef{e13d/cifar100-20t-keep/er/shared/adamw0.05-vs-adaml21e-4/acc/n}{10}
\pndef{e13d/cifar100-20t-keep/er/shared/adamw0.05-vs-adaml21e-4/acc/p}{$<$0.001}
\pndef{e13d/cifar100-20t-keep/er/shared/adamw0.05-vs-adaml21e-4/acc/wins}{10/10}
\pndef{e13d/cifar100-20t-keep/er/shared/adamw0.05-vs-adaml21e-4/probe/ci}{[$+$0.6, $+$1.7]}
\pndef{e13d/cifar100-20t-keep/er/shared/adamw0.05-vs-adaml21e-4/probe/diff}{$+$1.2}
\pndef{e13d/cifar100-20t-keep/er/shared/adamw0.05-vs-adaml21e-4/probe/hw}{0.5}
\pndef{e13d/cifar100-20t-keep/er/shared/adamw0.05-vs-adaml21e-4/probe/n}{10}
\pndef{e13d/cifar100-20t-keep/er/shared/adamw0.05-vs-adaml21e-4/probe/p}{$<$0.001}
\pndef{e13d/cifar100-20t-keep/er/shared/adamw0.05-vs-adaml21e-4/probe/wins}{9/10}
\pndef{e13d/cifar100-20t-keep/lwf/shared/adaml21e-4-vs-adam0/acc/ci}{[$-$11.3, $-$8.0]}
\pndef{e13d/cifar100-20t-keep/lwf/shared/adaml21e-4-vs-adam0/acc/diff}{$-$9.7}
\pndef{e13d/cifar100-20t-keep/lwf/shared/adaml21e-4-vs-adam0/acc/hw}{1.7}
\pndef{e13d/cifar100-20t-keep/lwf/shared/adaml21e-4-vs-adam0/acc/n}{10}
\pndef{e13d/cifar100-20t-keep/lwf/shared/adaml21e-4-vs-adam0/acc/p}{$<$0.001}
\pndef{e13d/cifar100-20t-keep/lwf/shared/adaml21e-4-vs-adam0/acc/wins}{0/10}
\pndef{e13d/cifar100-20t-keep/lwf/shared/adaml21e-4-vs-adam0/probe/ci}{[$-$2.2, $-$1.0]}
\pndef{e13d/cifar100-20t-keep/lwf/shared/adaml21e-4-vs-adam0/probe/diff}{$-$1.6}
\pndef{e13d/cifar100-20t-keep/lwf/shared/adaml21e-4-vs-adam0/probe/hw}{0.6}
\pndef{e13d/cifar100-20t-keep/lwf/shared/adaml21e-4-vs-adam0/probe/n}{10}
\pndef{e13d/cifar100-20t-keep/lwf/shared/adaml21e-4-vs-adam0/probe/p}{$<$0.001}
\pndef{e13d/cifar100-20t-keep/lwf/shared/adaml21e-4-vs-adam0/probe/wins}{0/10}
\pndef{e13d/cifar100-20t-keep/lwf/shared/adaml21e-4-vs-adamw0.05/acc/ci}{[$-$10.3, $-$7.1]}
\pndef{e13d/cifar100-20t-keep/lwf/shared/adaml21e-4-vs-adamw0.05/acc/diff}{$-$8.7}
\pndef{e13d/cifar100-20t-keep/lwf/shared/adaml21e-4-vs-adamw0.05/acc/hw}{1.6}
\pndef{e13d/cifar100-20t-keep/lwf/shared/adaml21e-4-vs-adamw0.05/acc/n}{10}
\pndef{e13d/cifar100-20t-keep/lwf/shared/adaml21e-4-vs-adamw0.05/acc/p}{$<$0.001}
\pndef{e13d/cifar100-20t-keep/lwf/shared/adaml21e-4-vs-adamw0.05/acc/wins}{0/10}
\pndef{e13d/cifar100-20t-keep/lwf/shared/adaml21e-4-vs-adamw0.05/probe/ci}{[$-$2.2, $-$1.1]}
\pndef{e13d/cifar100-20t-keep/lwf/shared/adaml21e-4-vs-adamw0.05/probe/diff}{$-$1.6}
\pndef{e13d/cifar100-20t-keep/lwf/shared/adaml21e-4-vs-adamw0.05/probe/hw}{0.6}
\pndef{e13d/cifar100-20t-keep/lwf/shared/adaml21e-4-vs-adamw0.05/probe/n}{10}
\pndef{e13d/cifar100-20t-keep/lwf/shared/adaml21e-4-vs-adamw0.05/probe/p}{$<$0.001}
\pndef{e13d/cifar100-20t-keep/lwf/shared/adaml21e-4-vs-adamw0.05/probe/wins}{0/10}
\pndef{e13d/cifar100-20t-keep/lwf/shared/adamw0.05-vs-adam0/acc/ci}{[$-$1.8, $-$0.2]}
\pndef{e13d/cifar100-20t-keep/lwf/shared/adamw0.05-vs-adam0/acc/diff}{$-$1.0}
\pndef{e13d/cifar100-20t-keep/lwf/shared/adamw0.05-vs-adam0/acc/hw}{0.8}
\pndef{e13d/cifar100-20t-keep/lwf/shared/adamw0.05-vs-adam0/acc/n}{10}
\pndef{e13d/cifar100-20t-keep/lwf/shared/adamw0.05-vs-adam0/acc/p}{0.024}
\pndef{e13d/cifar100-20t-keep/lwf/shared/adamw0.05-vs-adam0/acc/wins}{2/10}
\pndef{e13d/cifar100-20t-keep/lwf/shared/adamw0.05-vs-adam0/probe/ci}{[$-$0.2, $+$0.2]}
\pndef{e13d/cifar100-20t-keep/lwf/shared/adamw0.05-vs-adam0/probe/diff}{0.0}
\pndef{e13d/cifar100-20t-keep/lwf/shared/adamw0.05-vs-adam0/probe/hw}{0.2}
\pndef{e13d/cifar100-20t-keep/lwf/shared/adamw0.05-vs-adam0/probe/n}{10}
\pndef{e13d/cifar100-20t-keep/lwf/shared/adamw0.05-vs-adam0/probe/p}{0.930}
\pndef{e13d/cifar100-20t-keep/lwf/shared/adamw0.05-vs-adam0/probe/wins}{6/10}
\pndef{e13d/cifar100-20t-keep/lwf/shared/adamw0.05-vs-adaml21e-4/acc/ci}{[$+$7.1, $+$10.3]}
\pndef{e13d/cifar100-20t-keep/lwf/shared/adamw0.05-vs-adaml21e-4/acc/diff}{$+$8.7}
\pndef{e13d/cifar100-20t-keep/lwf/shared/adamw0.05-vs-adaml21e-4/acc/hw}{1.6}
\pndef{e13d/cifar100-20t-keep/lwf/shared/adamw0.05-vs-adaml21e-4/acc/n}{10}
\pndef{e13d/cifar100-20t-keep/lwf/shared/adamw0.05-vs-adaml21e-4/acc/p}{$<$0.001}
\pndef{e13d/cifar100-20t-keep/lwf/shared/adamw0.05-vs-adaml21e-4/acc/wins}{10/10}
\pndef{e13d/cifar100-20t-keep/lwf/shared/adamw0.05-vs-adaml21e-4/probe/ci}{[$+$1.1, $+$2.2]}
\pndef{e13d/cifar100-20t-keep/lwf/shared/adamw0.05-vs-adaml21e-4/probe/diff}{$+$1.6}
\pndef{e13d/cifar100-20t-keep/lwf/shared/adamw0.05-vs-adaml21e-4/probe/hw}{0.6}
\pndef{e13d/cifar100-20t-keep/lwf/shared/adamw0.05-vs-adaml21e-4/probe/n}{10}
\pndef{e13d/cifar100-20t-keep/lwf/shared/adamw0.05-vs-adaml21e-4/probe/p}{$<$0.001}
\pndef{e13d/cifar100-20t-keep/lwf/shared/adamw0.05-vs-adaml21e-4/probe/wins}{10/10}
\pndef{e13d/cifar100-20t-keep/lwf/shared_reinit/adaml21e-4-vs-adam0/acc/ci}{[$-$11.4, $-$6.2]}
\pndef{e13d/cifar100-20t-keep/lwf/shared_reinit/adaml21e-4-vs-adam0/acc/diff}{$-$8.8}
\pndef{e13d/cifar100-20t-keep/lwf/shared_reinit/adaml21e-4-vs-adam0/acc/hw}{2.6}
\pndef{e13d/cifar100-20t-keep/lwf/shared_reinit/adaml21e-4-vs-adam0/acc/n}{5}
\pndef{e13d/cifar100-20t-keep/lwf/shared_reinit/adaml21e-4-vs-adam0/acc/p}{$<$0.001}
\pndef{e13d/cifar100-20t-keep/lwf/shared_reinit/adaml21e-4-vs-adam0/acc/wins}{0/5}
\pndef{e13d/cifar100-20t-keep/lwf/shared_reinit/adaml21e-4-vs-adam0/probe/ci}{[$-$1.7, $-$0.6]}
\pndef{e13d/cifar100-20t-keep/lwf/shared_reinit/adaml21e-4-vs-adam0/probe/diff}{$-$1.1}
\pndef{e13d/cifar100-20t-keep/lwf/shared_reinit/adaml21e-4-vs-adam0/probe/hw}{0.6}
\pndef{e13d/cifar100-20t-keep/lwf/shared_reinit/adaml21e-4-vs-adam0/probe/n}{5}
\pndef{e13d/cifar100-20t-keep/lwf/shared_reinit/adaml21e-4-vs-adam0/probe/p}{0.005}
\pndef{e13d/cifar100-20t-keep/lwf/shared_reinit/adaml21e-4-vs-adam0/probe/wins}{0/5}
\pndef{e13d/cifar100-20t-keep/lwf/shared_reinit/adaml21e-4-vs-adamw0.05/acc/ci}{[$-$11.0, $-$4.9]}
\pndef{e13d/cifar100-20t-keep/lwf/shared_reinit/adaml21e-4-vs-adamw0.05/acc/diff}{$-$8.0}
\pndef{e13d/cifar100-20t-keep/lwf/shared_reinit/adaml21e-4-vs-adamw0.05/acc/hw}{3.0}
\pndef{e13d/cifar100-20t-keep/lwf/shared_reinit/adaml21e-4-vs-adamw0.05/acc/n}{5}
\pndef{e13d/cifar100-20t-keep/lwf/shared_reinit/adaml21e-4-vs-adamw0.05/acc/p}{0.002}
\pndef{e13d/cifar100-20t-keep/lwf/shared_reinit/adaml21e-4-vs-adamw0.05/acc/wins}{0/5}
\pndef{e13d/cifar100-20t-keep/lwf/shared_reinit/adaml21e-4-vs-adamw0.05/probe/ci}{[$-$2.1, $-$0.9]}
\pndef{e13d/cifar100-20t-keep/lwf/shared_reinit/adaml21e-4-vs-adamw0.05/probe/diff}{$-$1.5}
\pndef{e13d/cifar100-20t-keep/lwf/shared_reinit/adaml21e-4-vs-adamw0.05/probe/hw}{0.6}
\pndef{e13d/cifar100-20t-keep/lwf/shared_reinit/adaml21e-4-vs-adamw0.05/probe/n}{5}
\pndef{e13d/cifar100-20t-keep/lwf/shared_reinit/adaml21e-4-vs-adamw0.05/probe/p}{0.002}
\pndef{e13d/cifar100-20t-keep/lwf/shared_reinit/adaml21e-4-vs-adamw0.05/probe/wins}{0/5}
\pndef{e13d/cifar100-20t-keep/lwf/shared_reinit/adamw0.05-vs-adam0/acc/ci}{[$-$2.4, $+$0.7]}
\pndef{e13d/cifar100-20t-keep/lwf/shared_reinit/adamw0.05-vs-adam0/acc/diff}{$-$0.9}
\pndef{e13d/cifar100-20t-keep/lwf/shared_reinit/adamw0.05-vs-adam0/acc/hw}{1.6}
\pndef{e13d/cifar100-20t-keep/lwf/shared_reinit/adamw0.05-vs-adam0/acc/n}{5}
\pndef{e13d/cifar100-20t-keep/lwf/shared_reinit/adamw0.05-vs-adam0/acc/p}{0.194}
\pndef{e13d/cifar100-20t-keep/lwf/shared_reinit/adamw0.05-vs-adam0/acc/wins}{1/5}
\pndef{e13d/cifar100-20t-keep/lwf/shared_reinit/adamw0.05-vs-adam0/probe/ci}{[0.0, $+$0.7]}
\pndef{e13d/cifar100-20t-keep/lwf/shared_reinit/adamw0.05-vs-adam0/probe/diff}{$+$0.3}
\pndef{e13d/cifar100-20t-keep/lwf/shared_reinit/adamw0.05-vs-adam0/probe/hw}{0.4}
\pndef{e13d/cifar100-20t-keep/lwf/shared_reinit/adamw0.05-vs-adam0/probe/n}{5}
\pndef{e13d/cifar100-20t-keep/lwf/shared_reinit/adamw0.05-vs-adam0/probe/p}{0.068}
\pndef{e13d/cifar100-20t-keep/lwf/shared_reinit/adamw0.05-vs-adam0/probe/wins}{4/5}
\pndef{e13d/cifar100-20t-keep/lwf/shared_reinit/adamw0.05-vs-adaml21e-4/acc/ci}{[$+$4.9, $+$11.0]}
\pndef{e13d/cifar100-20t-keep/lwf/shared_reinit/adamw0.05-vs-adaml21e-4/acc/diff}{$+$8.0}
\pndef{e13d/cifar100-20t-keep/lwf/shared_reinit/adamw0.05-vs-adaml21e-4/acc/hw}{3.0}
\pndef{e13d/cifar100-20t-keep/lwf/shared_reinit/adamw0.05-vs-adaml21e-4/acc/n}{5}
\pndef{e13d/cifar100-20t-keep/lwf/shared_reinit/adamw0.05-vs-adaml21e-4/acc/p}{0.002}
\pndef{e13d/cifar100-20t-keep/lwf/shared_reinit/adamw0.05-vs-adaml21e-4/acc/wins}{5/5}
\pndef{e13d/cifar100-20t-keep/lwf/shared_reinit/adamw0.05-vs-adaml21e-4/probe/ci}{[$+$0.9, $+$2.1]}
\pndef{e13d/cifar100-20t-keep/lwf/shared_reinit/adamw0.05-vs-adaml21e-4/probe/diff}{$+$1.5}
\pndef{e13d/cifar100-20t-keep/lwf/shared_reinit/adamw0.05-vs-adaml21e-4/probe/hw}{0.6}
\pndef{e13d/cifar100-20t-keep/lwf/shared_reinit/adamw0.05-vs-adaml21e-4/probe/n}{5}
\pndef{e13d/cifar100-20t-keep/lwf/shared_reinit/adamw0.05-vs-adaml21e-4/probe/p}{0.002}
\pndef{e13d/cifar100-20t-keep/lwf/shared_reinit/adamw0.05-vs-adaml21e-4/probe/wins}{5/5}
\pndef{e13d/cifar100-20t-keep/uniform/shared/adaml21e-4-vs-adam0/acc/ci}{[$-$7.6, $-$1.6]}
\pndef{e13d/cifar100-20t-keep/uniform/shared/adaml21e-4-vs-adam0/acc/diff}{$-$4.6}
\pndef{e13d/cifar100-20t-keep/uniform/shared/adaml21e-4-vs-adam0/acc/hw}{3.0}
\pndef{e13d/cifar100-20t-keep/uniform/shared/adaml21e-4-vs-adam0/acc/n}{10}
\pndef{e13d/cifar100-20t-keep/uniform/shared/adaml21e-4-vs-adam0/acc/p}{0.007}
\pndef{e13d/cifar100-20t-keep/uniform/shared/adaml21e-4-vs-adam0/acc/wins}{1/10}
\pndef{e13d/cifar100-20t-keep/uniform/shared/adaml21e-4-vs-adam0/probe/ci}{[$-$4.8, $-$3.7]}
\pndef{e13d/cifar100-20t-keep/uniform/shared/adaml21e-4-vs-adam0/probe/diff}{$-$4.3}
\pndef{e13d/cifar100-20t-keep/uniform/shared/adaml21e-4-vs-adam0/probe/hw}{0.5}
\pndef{e13d/cifar100-20t-keep/uniform/shared/adaml21e-4-vs-adam0/probe/n}{10}
\pndef{e13d/cifar100-20t-keep/uniform/shared/adaml21e-4-vs-adam0/probe/p}{$<$0.001}
\pndef{e13d/cifar100-20t-keep/uniform/shared/adaml21e-4-vs-adam0/probe/wins}{0/10}
\pndef{e13d/cifar100-20t-keep/uniform/shared/adaml21e-4-vs-adamw0.05/acc/ci}{[$-$7.8, $-$2.4]}
\pndef{e13d/cifar100-20t-keep/uniform/shared/adaml21e-4-vs-adamw0.05/acc/diff}{$-$5.1}
\pndef{e13d/cifar100-20t-keep/uniform/shared/adaml21e-4-vs-adamw0.05/acc/hw}{2.7}
\pndef{e13d/cifar100-20t-keep/uniform/shared/adaml21e-4-vs-adamw0.05/acc/n}{10}
\pndef{e13d/cifar100-20t-keep/uniform/shared/adaml21e-4-vs-adamw0.05/acc/p}{0.002}
\pndef{e13d/cifar100-20t-keep/uniform/shared/adaml21e-4-vs-adamw0.05/acc/wins}{1/10}
\pndef{e13d/cifar100-20t-keep/uniform/shared/adaml21e-4-vs-adamw0.05/probe/ci}{[$-$4.9, $-$3.3]}
\pndef{e13d/cifar100-20t-keep/uniform/shared/adaml21e-4-vs-adamw0.05/probe/diff}{$-$4.1}
\pndef{e13d/cifar100-20t-keep/uniform/shared/adaml21e-4-vs-adamw0.05/probe/hw}{0.8}
\pndef{e13d/cifar100-20t-keep/uniform/shared/adaml21e-4-vs-adamw0.05/probe/n}{10}
\pndef{e13d/cifar100-20t-keep/uniform/shared/adaml21e-4-vs-adamw0.05/probe/p}{$<$0.001}
\pndef{e13d/cifar100-20t-keep/uniform/shared/adaml21e-4-vs-adamw0.05/probe/wins}{0/10}
\pndef{e13d/cifar100-20t-keep/uniform/shared/adamw0.05-vs-adam0/acc/ci}{[$-$1.6, $+$2.6]}
\pndef{e13d/cifar100-20t-keep/uniform/shared/adamw0.05-vs-adam0/acc/diff}{$+$0.5}
\pndef{e13d/cifar100-20t-keep/uniform/shared/adamw0.05-vs-adam0/acc/hw}{2.1}
\pndef{e13d/cifar100-20t-keep/uniform/shared/adamw0.05-vs-adam0/acc/n}{10}
\pndef{e13d/cifar100-20t-keep/uniform/shared/adamw0.05-vs-adam0/acc/p}{0.613}
\pndef{e13d/cifar100-20t-keep/uniform/shared/adamw0.05-vs-adam0/acc/wins}{7/10}
\pndef{e13d/cifar100-20t-keep/uniform/shared/adamw0.05-vs-adam0/probe/ci}{[$-$0.8, $+$0.4]}
\pndef{e13d/cifar100-20t-keep/uniform/shared/adamw0.05-vs-adam0/probe/diff}{$-$0.2}
\pndef{e13d/cifar100-20t-keep/uniform/shared/adamw0.05-vs-adam0/probe/hw}{0.6}
\pndef{e13d/cifar100-20t-keep/uniform/shared/adamw0.05-vs-adam0/probe/n}{10}
\pndef{e13d/cifar100-20t-keep/uniform/shared/adamw0.05-vs-adam0/probe/p}{0.509}
\pndef{e13d/cifar100-20t-keep/uniform/shared/adamw0.05-vs-adam0/probe/wins}{4/10}
\pndef{e13d/cifar100-20t-keep/uniform/shared/adamw0.05-vs-adaml21e-4/acc/ci}{[$+$2.4, $+$7.8]}
\pndef{e13d/cifar100-20t-keep/uniform/shared/adamw0.05-vs-adaml21e-4/acc/diff}{$+$5.1}
\pndef{e13d/cifar100-20t-keep/uniform/shared/adamw0.05-vs-adaml21e-4/acc/hw}{2.7}
\pndef{e13d/cifar100-20t-keep/uniform/shared/adamw0.05-vs-adaml21e-4/acc/n}{10}
\pndef{e13d/cifar100-20t-keep/uniform/shared/adamw0.05-vs-adaml21e-4/acc/p}{0.002}
\pndef{e13d/cifar100-20t-keep/uniform/shared/adamw0.05-vs-adaml21e-4/acc/wins}{9/10}
\pndef{e13d/cifar100-20t-keep/uniform/shared/adamw0.05-vs-adaml21e-4/probe/ci}{[$+$3.3, $+$4.9]}
\pndef{e13d/cifar100-20t-keep/uniform/shared/adamw0.05-vs-adaml21e-4/probe/diff}{$+$4.1}
\pndef{e13d/cifar100-20t-keep/uniform/shared/adamw0.05-vs-adaml21e-4/probe/hw}{0.8}
\pndef{e13d/cifar100-20t-keep/uniform/shared/adamw0.05-vs-adaml21e-4/probe/n}{10}
\pndef{e13d/cifar100-20t-keep/uniform/shared/adamw0.05-vs-adaml21e-4/probe/p}{$<$0.001}
\pndef{e13d/cifar100-20t-keep/uniform/shared/adamw0.05-vs-adaml21e-4/probe/wins}{10/10}
\pndef{e13d/cifar100-20t-keep/uniform/shared_reinit/adaml21e-4-vs-adam0/acc/ci}{[$-$14.3, $-$5.5]}
\pndef{e13d/cifar100-20t-keep/uniform/shared_reinit/adaml21e-4-vs-adam0/acc/diff}{$-$9.9}
\pndef{e13d/cifar100-20t-keep/uniform/shared_reinit/adaml21e-4-vs-adam0/acc/hw}{4.4}
\pndef{e13d/cifar100-20t-keep/uniform/shared_reinit/adaml21e-4-vs-adam0/acc/n}{5}
\pndef{e13d/cifar100-20t-keep/uniform/shared_reinit/adaml21e-4-vs-adam0/acc/p}{0.003}
\pndef{e13d/cifar100-20t-keep/uniform/shared_reinit/adaml21e-4-vs-adam0/acc/wins}{0/5}
\pndef{e13d/cifar100-20t-keep/uniform/shared_reinit/adaml21e-4-vs-adam0/probe/ci}{[$-$4.1, $-$1.7]}
\pndef{e13d/cifar100-20t-keep/uniform/shared_reinit/adaml21e-4-vs-adam0/probe/diff}{$-$2.9}
\pndef{e13d/cifar100-20t-keep/uniform/shared_reinit/adaml21e-4-vs-adam0/probe/hw}{1.2}
\pndef{e13d/cifar100-20t-keep/uniform/shared_reinit/adaml21e-4-vs-adam0/probe/n}{5}
\pndef{e13d/cifar100-20t-keep/uniform/shared_reinit/adaml21e-4-vs-adam0/probe/p}{0.003}
\pndef{e13d/cifar100-20t-keep/uniform/shared_reinit/adaml21e-4-vs-adam0/probe/wins}{0/5}
\pndef{e13d/cifar100-20t-keep/uniform/shared_reinit/adaml21e-4-vs-adamw0.05/acc/ci}{[$-$10.6, $+$0.4]}
\pndef{e13d/cifar100-20t-keep/uniform/shared_reinit/adaml21e-4-vs-adamw0.05/acc/diff}{$-$5.1}
\pndef{e13d/cifar100-20t-keep/uniform/shared_reinit/adaml21e-4-vs-adamw0.05/acc/hw}{5.5}
\pndef{e13d/cifar100-20t-keep/uniform/shared_reinit/adaml21e-4-vs-adamw0.05/acc/n}{5}
\pndef{e13d/cifar100-20t-keep/uniform/shared_reinit/adaml21e-4-vs-adamw0.05/acc/p}{0.061}
\pndef{e13d/cifar100-20t-keep/uniform/shared_reinit/adaml21e-4-vs-adamw0.05/acc/wins}{0/5}
\pndef{e13d/cifar100-20t-keep/uniform/shared_reinit/adaml21e-4-vs-adamw0.05/probe/ci}{[$-$4.3, $-$1.3]}
\pndef{e13d/cifar100-20t-keep/uniform/shared_reinit/adaml21e-4-vs-adamw0.05/probe/diff}{$-$2.8}
\pndef{e13d/cifar100-20t-keep/uniform/shared_reinit/adaml21e-4-vs-adamw0.05/probe/hw}{1.5}
\pndef{e13d/cifar100-20t-keep/uniform/shared_reinit/adaml21e-4-vs-adamw0.05/probe/n}{5}
\pndef{e13d/cifar100-20t-keep/uniform/shared_reinit/adaml21e-4-vs-adamw0.05/probe/p}{0.006}
\pndef{e13d/cifar100-20t-keep/uniform/shared_reinit/adaml21e-4-vs-adamw0.05/probe/wins}{0/5}
\pndef{e13d/cifar100-20t-keep/uniform/shared_reinit/adamw0.05-vs-adam0/acc/ci}{[$-$8.7, $-$0.9]}
\pndef{e13d/cifar100-20t-keep/uniform/shared_reinit/adamw0.05-vs-adam0/acc/diff}{$-$4.8}
\pndef{e13d/cifar100-20t-keep/uniform/shared_reinit/adamw0.05-vs-adam0/acc/hw}{3.9}
\pndef{e13d/cifar100-20t-keep/uniform/shared_reinit/adamw0.05-vs-adam0/acc/n}{5}
\pndef{e13d/cifar100-20t-keep/uniform/shared_reinit/adamw0.05-vs-adam0/acc/p}{0.028}
\pndef{e13d/cifar100-20t-keep/uniform/shared_reinit/adamw0.05-vs-adam0/acc/wins}{1/5}
\pndef{e13d/cifar100-20t-keep/uniform/shared_reinit/adamw0.05-vs-adam0/probe/ci}{[$-$1.3, $+$1.1]}
\pndef{e13d/cifar100-20t-keep/uniform/shared_reinit/adamw0.05-vs-adam0/probe/diff}{$-$0.1}
\pndef{e13d/cifar100-20t-keep/uniform/shared_reinit/adamw0.05-vs-adam0/probe/hw}{1.2}
\pndef{e13d/cifar100-20t-keep/uniform/shared_reinit/adamw0.05-vs-adam0/probe/n}{5}
\pndef{e13d/cifar100-20t-keep/uniform/shared_reinit/adamw0.05-vs-adam0/probe/p}{0.799}
\pndef{e13d/cifar100-20t-keep/uniform/shared_reinit/adamw0.05-vs-adam0/probe/wins}{2/5}
\pndef{e13d/cifar100-20t-keep/uniform/shared_reinit/adamw0.05-vs-adaml21e-4/acc/ci}{[$-$0.4, $+$10.6]}
\pndef{e13d/cifar100-20t-keep/uniform/shared_reinit/adamw0.05-vs-adaml21e-4/acc/diff}{$+$5.1}
\pndef{e13d/cifar100-20t-keep/uniform/shared_reinit/adamw0.05-vs-adaml21e-4/acc/hw}{5.5}
\pndef{e13d/cifar100-20t-keep/uniform/shared_reinit/adamw0.05-vs-adaml21e-4/acc/n}{5}
\pndef{e13d/cifar100-20t-keep/uniform/shared_reinit/adamw0.05-vs-adaml21e-4/acc/p}{0.061}
\pndef{e13d/cifar100-20t-keep/uniform/shared_reinit/adamw0.05-vs-adaml21e-4/acc/wins}{5/5}
\pndef{e13d/cifar100-20t-keep/uniform/shared_reinit/adamw0.05-vs-adaml21e-4/probe/ci}{[$+$1.3, $+$4.3]}
\pndef{e13d/cifar100-20t-keep/uniform/shared_reinit/adamw0.05-vs-adaml21e-4/probe/diff}{$+$2.8}
\pndef{e13d/cifar100-20t-keep/uniform/shared_reinit/adamw0.05-vs-adaml21e-4/probe/hw}{1.5}
\pndef{e13d/cifar100-20t-keep/uniform/shared_reinit/adamw0.05-vs-adaml21e-4/probe/n}{5}
\pndef{e13d/cifar100-20t-keep/uniform/shared_reinit/adamw0.05-vs-adaml21e-4/probe/p}{0.006}
\pndef{e13d/cifar100-20t-keep/uniform/shared_reinit/adamw0.05-vs-adaml21e-4/probe/wins}{5/5}
\pndef{e13d/cifar100-20t/der/shared/adaml21e-4-vs-adam0/acc/ci}{[$-$4.5, $-$3.1]}
\pndef{e13d/cifar100-20t/der/shared/adaml21e-4-vs-adam0/acc/diff}{$-$3.8}
\pndef{e13d/cifar100-20t/der/shared/adaml21e-4-vs-adam0/acc/hw}{0.7}
\pndef{e13d/cifar100-20t/der/shared/adaml21e-4-vs-adam0/acc/n}{5}
\pndef{e13d/cifar100-20t/der/shared/adaml21e-4-vs-adam0/acc/p}{$<$0.001}
\pndef{e13d/cifar100-20t/der/shared/adaml21e-4-vs-adam0/acc/wins}{0/5}
\pndef{e13d/cifar100-20t/der/shared/adaml21e-4-vs-adam0/probe/ci}{[$-$2.7, $-$1.5]}
\pndef{e13d/cifar100-20t/der/shared/adaml21e-4-vs-adam0/probe/diff}{$-$2.1}
\pndef{e13d/cifar100-20t/der/shared/adaml21e-4-vs-adam0/probe/hw}{0.6}
\pndef{e13d/cifar100-20t/der/shared/adaml21e-4-vs-adam0/probe/n}{5}
\pndef{e13d/cifar100-20t/der/shared/adaml21e-4-vs-adam0/probe/p}{$<$0.001}
\pndef{e13d/cifar100-20t/der/shared/adaml21e-4-vs-adam0/probe/wins}{0/5}
\pndef{e13d/cifar100-20t/der/shared/adaml21e-4-vs-adaml25e-4/acc/ci}{[$+$2.9, $+$6.0]}
\pndef{e13d/cifar100-20t/der/shared/adaml21e-4-vs-adaml25e-4/acc/diff}{$+$4.5}
\pndef{e13d/cifar100-20t/der/shared/adaml21e-4-vs-adaml25e-4/acc/hw}{1.5}
\pndef{e13d/cifar100-20t/der/shared/adaml21e-4-vs-adaml25e-4/acc/n}{5}
\pndef{e13d/cifar100-20t/der/shared/adaml21e-4-vs-adaml25e-4/acc/p}{0.001}
\pndef{e13d/cifar100-20t/der/shared/adaml21e-4-vs-adaml25e-4/acc/wins}{5/5}
\pndef{e13d/cifar100-20t/der/shared/adaml21e-4-vs-adaml25e-4/probe/ci}{[$+$2.0, $+$3.6]}
\pndef{e13d/cifar100-20t/der/shared/adaml21e-4-vs-adaml25e-4/probe/diff}{$+$2.8}
\pndef{e13d/cifar100-20t/der/shared/adaml21e-4-vs-adaml25e-4/probe/hw}{0.8}
\pndef{e13d/cifar100-20t/der/shared/adaml21e-4-vs-adaml25e-4/probe/n}{5}
\pndef{e13d/cifar100-20t/der/shared/adaml21e-4-vs-adaml25e-4/probe/p}{$<$0.001}
\pndef{e13d/cifar100-20t/der/shared/adaml21e-4-vs-adaml25e-4/probe/wins}{5/5}
\pndef{e13d/cifar100-20t/der/shared/adaml21e-4-vs-adamw0.05/acc/ci}{[$-$4.6, $-$3.1]}
\pndef{e13d/cifar100-20t/der/shared/adaml21e-4-vs-adamw0.05/acc/diff}{$-$3.8}
\pndef{e13d/cifar100-20t/der/shared/adaml21e-4-vs-adamw0.05/acc/hw}{0.7}
\pndef{e13d/cifar100-20t/der/shared/adaml21e-4-vs-adamw0.05/acc/n}{5}
\pndef{e13d/cifar100-20t/der/shared/adaml21e-4-vs-adamw0.05/acc/p}{$<$0.001}
\pndef{e13d/cifar100-20t/der/shared/adaml21e-4-vs-adamw0.05/acc/wins}{0/5}
\pndef{e13d/cifar100-20t/der/shared/adaml21e-4-vs-adamw0.05/probe/ci}{[$-$2.3, $-$1.6]}
\pndef{e13d/cifar100-20t/der/shared/adaml21e-4-vs-adamw0.05/probe/diff}{$-$2.0}
\pndef{e13d/cifar100-20t/der/shared/adaml21e-4-vs-adamw0.05/probe/hw}{0.3}
\pndef{e13d/cifar100-20t/der/shared/adaml21e-4-vs-adamw0.05/probe/n}{5}
\pndef{e13d/cifar100-20t/der/shared/adaml21e-4-vs-adamw0.05/probe/p}{$<$0.001}
\pndef{e13d/cifar100-20t/der/shared/adaml21e-4-vs-adamw0.05/probe/wins}{0/5}
\pndef{e13d/cifar100-20t/der/shared/adaml21e-4-vs-sgd1e-4/acc/ci}{[$-$2.7, $-$2.0]}
\pndef{e13d/cifar100-20t/der/shared/adaml21e-4-vs-sgd1e-4/acc/diff}{$-$2.3}
\pndef{e13d/cifar100-20t/der/shared/adaml21e-4-vs-sgd1e-4/acc/hw}{0.4}
\pndef{e13d/cifar100-20t/der/shared/adaml21e-4-vs-sgd1e-4/acc/n}{5}
\pndef{e13d/cifar100-20t/der/shared/adaml21e-4-vs-sgd1e-4/acc/p}{$<$0.001}
\pndef{e13d/cifar100-20t/der/shared/adaml21e-4-vs-sgd1e-4/acc/wins}{0/5}
\pndef{e13d/cifar100-20t/der/shared/adaml21e-4-vs-sgd1e-4/probe/ci}{[$-$0.1, $+$1.3]}
\pndef{e13d/cifar100-20t/der/shared/adaml21e-4-vs-sgd1e-4/probe/diff}{$+$0.6}
\pndef{e13d/cifar100-20t/der/shared/adaml21e-4-vs-sgd1e-4/probe/hw}{0.7}
\pndef{e13d/cifar100-20t/der/shared/adaml21e-4-vs-sgd1e-4/probe/n}{5}
\pndef{e13d/cifar100-20t/der/shared/adaml21e-4-vs-sgd1e-4/probe/p}{0.079}
\pndef{e13d/cifar100-20t/der/shared/adaml21e-4-vs-sgd1e-4/probe/wins}{5/5}
\pndef{e13d/cifar100-20t/der/shared/adaml25e-4-vs-adam0/acc/ci}{[$-$9.7, $-$6.9]}
\pndef{e13d/cifar100-20t/der/shared/adaml25e-4-vs-adam0/acc/diff}{$-$8.3}
\pndef{e13d/cifar100-20t/der/shared/adaml25e-4-vs-adam0/acc/hw}{1.4}
\pndef{e13d/cifar100-20t/der/shared/adaml25e-4-vs-adam0/acc/n}{5}
\pndef{e13d/cifar100-20t/der/shared/adaml25e-4-vs-adam0/acc/p}{$<$0.001}
\pndef{e13d/cifar100-20t/der/shared/adaml25e-4-vs-adam0/acc/wins}{0/5}
\pndef{e13d/cifar100-20t/der/shared/adaml25e-4-vs-adam0/probe/ci}{[$-$5.5, $-$4.3]}
\pndef{e13d/cifar100-20t/der/shared/adaml25e-4-vs-adam0/probe/diff}{$-$4.9}
\pndef{e13d/cifar100-20t/der/shared/adaml25e-4-vs-adam0/probe/hw}{0.6}
\pndef{e13d/cifar100-20t/der/shared/adaml25e-4-vs-adam0/probe/n}{5}
\pndef{e13d/cifar100-20t/der/shared/adaml25e-4-vs-adam0/probe/p}{$<$0.001}
\pndef{e13d/cifar100-20t/der/shared/adaml25e-4-vs-adam0/probe/wins}{0/5}
\pndef{e13d/cifar100-20t/der/shared/adaml25e-4-vs-adaml21e-4/acc/ci}{[$-$6.0, $-$2.9]}
\pndef{e13d/cifar100-20t/der/shared/adaml25e-4-vs-adaml21e-4/acc/diff}{$-$4.5}
\pndef{e13d/cifar100-20t/der/shared/adaml25e-4-vs-adaml21e-4/acc/hw}{1.5}
\pndef{e13d/cifar100-20t/der/shared/adaml25e-4-vs-adaml21e-4/acc/n}{5}
\pndef{e13d/cifar100-20t/der/shared/adaml25e-4-vs-adaml21e-4/acc/p}{0.001}
\pndef{e13d/cifar100-20t/der/shared/adaml25e-4-vs-adaml21e-4/acc/wins}{0/5}
\pndef{e13d/cifar100-20t/der/shared/adaml25e-4-vs-adaml21e-4/probe/ci}{[$-$3.6, $-$2.0]}
\pndef{e13d/cifar100-20t/der/shared/adaml25e-4-vs-adaml21e-4/probe/diff}{$-$2.8}
\pndef{e13d/cifar100-20t/der/shared/adaml25e-4-vs-adaml21e-4/probe/hw}{0.8}
\pndef{e13d/cifar100-20t/der/shared/adaml25e-4-vs-adaml21e-4/probe/n}{5}
\pndef{e13d/cifar100-20t/der/shared/adaml25e-4-vs-adaml21e-4/probe/p}{$<$0.001}
\pndef{e13d/cifar100-20t/der/shared/adaml25e-4-vs-adaml21e-4/probe/wins}{0/5}
\pndef{e13d/cifar100-20t/der/shared/adaml25e-4-vs-adamw0.05/acc/ci}{[$-$9.7, $-$7.0]}
\pndef{e13d/cifar100-20t/der/shared/adaml25e-4-vs-adamw0.05/acc/diff}{$-$8.3}
\pndef{e13d/cifar100-20t/der/shared/adaml25e-4-vs-adamw0.05/acc/hw}{1.3}
\pndef{e13d/cifar100-20t/der/shared/adaml25e-4-vs-adamw0.05/acc/n}{5}
\pndef{e13d/cifar100-20t/der/shared/adaml25e-4-vs-adamw0.05/acc/p}{$<$0.001}
\pndef{e13d/cifar100-20t/der/shared/adaml25e-4-vs-adamw0.05/acc/wins}{0/5}
\pndef{e13d/cifar100-20t/der/shared/adaml25e-4-vs-adamw0.05/probe/ci}{[$-$5.4, $-$4.1]}
\pndef{e13d/cifar100-20t/der/shared/adaml25e-4-vs-adamw0.05/probe/diff}{$-$4.8}
\pndef{e13d/cifar100-20t/der/shared/adaml25e-4-vs-adamw0.05/probe/hw}{0.6}
\pndef{e13d/cifar100-20t/der/shared/adaml25e-4-vs-adamw0.05/probe/n}{5}
\pndef{e13d/cifar100-20t/der/shared/adaml25e-4-vs-adamw0.05/probe/p}{$<$0.001}
\pndef{e13d/cifar100-20t/der/shared/adaml25e-4-vs-adamw0.05/probe/wins}{0/5}
\pndef{e13d/cifar100-20t/der/shared/adaml25e-4-vs-sgd1e-4/acc/ci}{[$-$8.5, $-$5.1]}
\pndef{e13d/cifar100-20t/der/shared/adaml25e-4-vs-sgd1e-4/acc/diff}{$-$6.8}
\pndef{e13d/cifar100-20t/der/shared/adaml25e-4-vs-sgd1e-4/acc/hw}{1.7}
\pndef{e13d/cifar100-20t/der/shared/adaml25e-4-vs-sgd1e-4/acc/n}{5}
\pndef{e13d/cifar100-20t/der/shared/adaml25e-4-vs-sgd1e-4/acc/p}{$<$0.001}
\pndef{e13d/cifar100-20t/der/shared/adaml25e-4-vs-sgd1e-4/acc/wins}{0/5}
\pndef{e13d/cifar100-20t/der/shared/adaml25e-4-vs-sgd1e-4/probe/ci}{[$-$3.4, $-$1.0]}
\pndef{e13d/cifar100-20t/der/shared/adaml25e-4-vs-sgd1e-4/probe/diff}{$-$2.2}
\pndef{e13d/cifar100-20t/der/shared/adaml25e-4-vs-sgd1e-4/probe/hw}{1.2}
\pndef{e13d/cifar100-20t/der/shared/adaml25e-4-vs-sgd1e-4/probe/n}{5}
\pndef{e13d/cifar100-20t/der/shared/adaml25e-4-vs-sgd1e-4/probe/p}{0.006}
\pndef{e13d/cifar100-20t/der/shared/adaml25e-4-vs-sgd1e-4/probe/wins}{0/5}
\pndef{e13d/cifar100-20t/der/shared/adamw0.05-vs-adam0/acc/ci}{[$-$0.4, $+$0.5]}
\pndef{e13d/cifar100-20t/der/shared/adamw0.05-vs-adam0/acc/diff}{0.0}
\pndef{e13d/cifar100-20t/der/shared/adamw0.05-vs-adam0/acc/hw}{0.5}
\pndef{e13d/cifar100-20t/der/shared/adamw0.05-vs-adam0/acc/n}{5}
\pndef{e13d/cifar100-20t/der/shared/adamw0.05-vs-adam0/acc/p}{0.801}
\pndef{e13d/cifar100-20t/der/shared/adamw0.05-vs-adam0/acc/wins}{3/5}
\pndef{e13d/cifar100-20t/der/shared/adamw0.05-vs-adam0/probe/ci}{[$-$0.6, $+$0.3]}
\pndef{e13d/cifar100-20t/der/shared/adamw0.05-vs-adam0/probe/diff}{$-$0.1}
\pndef{e13d/cifar100-20t/der/shared/adamw0.05-vs-adam0/probe/hw}{0.4}
\pndef{e13d/cifar100-20t/der/shared/adamw0.05-vs-adam0/probe/n}{5}
\pndef{e13d/cifar100-20t/der/shared/adamw0.05-vs-adam0/probe/p}{0.467}
\pndef{e13d/cifar100-20t/der/shared/adamw0.05-vs-adam0/probe/wins}{2/5}
\pndef{e13d/cifar100-20t/der/shared/adamw0.05-vs-adaml21e-4/acc/ci}{[$+$3.1, $+$4.6]}
\pndef{e13d/cifar100-20t/der/shared/adamw0.05-vs-adaml21e-4/acc/diff}{$+$3.8}
\pndef{e13d/cifar100-20t/der/shared/adamw0.05-vs-adaml21e-4/acc/hw}{0.7}
\pndef{e13d/cifar100-20t/der/shared/adamw0.05-vs-adaml21e-4/acc/n}{5}
\pndef{e13d/cifar100-20t/der/shared/adamw0.05-vs-adaml21e-4/acc/p}{$<$0.001}
\pndef{e13d/cifar100-20t/der/shared/adamw0.05-vs-adaml21e-4/acc/wins}{5/5}
\pndef{e13d/cifar100-20t/der/shared/adamw0.05-vs-adaml21e-4/probe/ci}{[$+$1.6, $+$2.3]}
\pndef{e13d/cifar100-20t/der/shared/adamw0.05-vs-adaml21e-4/probe/diff}{$+$2.0}
\pndef{e13d/cifar100-20t/der/shared/adamw0.05-vs-adaml21e-4/probe/hw}{0.3}
\pndef{e13d/cifar100-20t/der/shared/adamw0.05-vs-adaml21e-4/probe/n}{5}
\pndef{e13d/cifar100-20t/der/shared/adamw0.05-vs-adaml21e-4/probe/p}{$<$0.001}
\pndef{e13d/cifar100-20t/der/shared/adamw0.05-vs-adaml21e-4/probe/wins}{5/5}
\pndef{e13d/cifar100-20t/der/shared/adamw0.05-vs-adaml25e-4/acc/ci}{[$+$7.0, $+$9.7]}
\pndef{e13d/cifar100-20t/der/shared/adamw0.05-vs-adaml25e-4/acc/diff}{$+$8.3}
\pndef{e13d/cifar100-20t/der/shared/adamw0.05-vs-adaml25e-4/acc/hw}{1.3}
\pndef{e13d/cifar100-20t/der/shared/adamw0.05-vs-adaml25e-4/acc/n}{5}
\pndef{e13d/cifar100-20t/der/shared/adamw0.05-vs-adaml25e-4/acc/p}{$<$0.001}
\pndef{e13d/cifar100-20t/der/shared/adamw0.05-vs-adaml25e-4/acc/wins}{5/5}
\pndef{e13d/cifar100-20t/der/shared/adamw0.05-vs-adaml25e-4/probe/ci}{[$+$4.1, $+$5.4]}
\pndef{e13d/cifar100-20t/der/shared/adamw0.05-vs-adaml25e-4/probe/diff}{$+$4.8}
\pndef{e13d/cifar100-20t/der/shared/adamw0.05-vs-adaml25e-4/probe/hw}{0.6}
\pndef{e13d/cifar100-20t/der/shared/adamw0.05-vs-adaml25e-4/probe/n}{5}
\pndef{e13d/cifar100-20t/der/shared/adamw0.05-vs-adaml25e-4/probe/p}{$<$0.001}
\pndef{e13d/cifar100-20t/der/shared/adamw0.05-vs-adaml25e-4/probe/wins}{5/5}
\pndef{e13d/cifar100-20t/der/shared/adamw0.05-vs-sgd1e-4/acc/ci}{[$+$0.6, $+$2.4]}
\pndef{e13d/cifar100-20t/der/shared/adamw0.05-vs-sgd1e-4/acc/diff}{$+$1.5}
\pndef{e13d/cifar100-20t/der/shared/adamw0.05-vs-sgd1e-4/acc/hw}{0.9}
\pndef{e13d/cifar100-20t/der/shared/adamw0.05-vs-sgd1e-4/acc/n}{5}
\pndef{e13d/cifar100-20t/der/shared/adamw0.05-vs-sgd1e-4/acc/p}{0.010}
\pndef{e13d/cifar100-20t/der/shared/adamw0.05-vs-sgd1e-4/acc/wins}{5/5}
\pndef{e13d/cifar100-20t/der/shared/adamw0.05-vs-sgd1e-4/probe/ci}{[$+$1.8, $+$3.3]}
\pndef{e13d/cifar100-20t/der/shared/adamw0.05-vs-sgd1e-4/probe/diff}{$+$2.6}
\pndef{e13d/cifar100-20t/der/shared/adamw0.05-vs-sgd1e-4/probe/hw}{0.7}
\pndef{e13d/cifar100-20t/der/shared/adamw0.05-vs-sgd1e-4/probe/n}{5}
\pndef{e13d/cifar100-20t/der/shared/adamw0.05-vs-sgd1e-4/probe/p}{$<$0.001}
\pndef{e13d/cifar100-20t/der/shared/adamw0.05-vs-sgd1e-4/probe/wins}{5/5}
\pndef{e13d/cifar100-20t/er/separate/adaml21e-4-vs-adam0/acc/ci}{[$-$5.4, $-$3.3]}
\pndef{e13d/cifar100-20t/er/separate/adaml21e-4-vs-adam0/acc/diff}{$-$4.4}
\pndef{e13d/cifar100-20t/er/separate/adaml21e-4-vs-adam0/acc/hw}{1.1}
\pndef{e13d/cifar100-20t/er/separate/adaml21e-4-vs-adam0/acc/n}{5}
\pndef{e13d/cifar100-20t/er/separate/adaml21e-4-vs-adam0/acc/p}{$<$0.001}
\pndef{e13d/cifar100-20t/er/separate/adaml21e-4-vs-adam0/acc/wins}{0/5}
\pndef{e13d/cifar100-20t/er/separate/adaml21e-4-vs-adam0/probe/ci}{[$-$3.5, $-$1.8]}
\pndef{e13d/cifar100-20t/er/separate/adaml21e-4-vs-adam0/probe/diff}{$-$2.7}
\pndef{e13d/cifar100-20t/er/separate/adaml21e-4-vs-adam0/probe/hw}{0.9}
\pndef{e13d/cifar100-20t/er/separate/adaml21e-4-vs-adam0/probe/n}{5}
\pndef{e13d/cifar100-20t/er/separate/adaml21e-4-vs-adam0/probe/p}{0.001}
\pndef{e13d/cifar100-20t/er/separate/adaml21e-4-vs-adam0/probe/wins}{0/5}
\pndef{e13d/cifar100-20t/er/separate/adaml21e-4-vs-adaml25e-4/acc/ci}{[$+$6.1, $+$9.4]}
\pndef{e13d/cifar100-20t/er/separate/adaml21e-4-vs-adaml25e-4/acc/diff}{$+$7.7}
\pndef{e13d/cifar100-20t/er/separate/adaml21e-4-vs-adaml25e-4/acc/hw}{1.7}
\pndef{e13d/cifar100-20t/er/separate/adaml21e-4-vs-adaml25e-4/acc/n}{5}
\pndef{e13d/cifar100-20t/er/separate/adaml21e-4-vs-adaml25e-4/acc/p}{$<$0.001}
\pndef{e13d/cifar100-20t/er/separate/adaml21e-4-vs-adaml25e-4/acc/wins}{5/5}
\pndef{e13d/cifar100-20t/er/separate/adaml21e-4-vs-adaml25e-4/probe/ci}{[$+$3.9, $+$5.8]}
\pndef{e13d/cifar100-20t/er/separate/adaml21e-4-vs-adaml25e-4/probe/diff}{$+$4.8}
\pndef{e13d/cifar100-20t/er/separate/adaml21e-4-vs-adaml25e-4/probe/hw}{1.0}
\pndef{e13d/cifar100-20t/er/separate/adaml21e-4-vs-adaml25e-4/probe/n}{5}
\pndef{e13d/cifar100-20t/er/separate/adaml21e-4-vs-adaml25e-4/probe/p}{$<$0.001}
\pndef{e13d/cifar100-20t/er/separate/adaml21e-4-vs-adaml25e-4/probe/wins}{5/5}
\pndef{e13d/cifar100-20t/er/separate/adaml21e-4-vs-adaml2masked5e-4/acc/ci}{[$+$1.7, $+$3.8]}
\pndef{e13d/cifar100-20t/er/separate/adaml21e-4-vs-adaml2masked5e-4/acc/diff}{$+$2.8}
\pndef{e13d/cifar100-20t/er/separate/adaml21e-4-vs-adaml2masked5e-4/acc/hw}{1.1}
\pndef{e13d/cifar100-20t/er/separate/adaml21e-4-vs-adaml2masked5e-4/acc/n}{5}
\pndef{e13d/cifar100-20t/er/separate/adaml21e-4-vs-adaml2masked5e-4/acc/p}{0.002}
\pndef{e13d/cifar100-20t/er/separate/adaml21e-4-vs-adaml2masked5e-4/acc/wins}{5/5}
\pndef{e13d/cifar100-20t/er/separate/adaml21e-4-vs-adaml2masked5e-4/probe/ci}{[$+$0.4, $+$2.1]}
\pndef{e13d/cifar100-20t/er/separate/adaml21e-4-vs-adaml2masked5e-4/probe/diff}{$+$1.2}
\pndef{e13d/cifar100-20t/er/separate/adaml21e-4-vs-adaml2masked5e-4/probe/hw}{0.8}
\pndef{e13d/cifar100-20t/er/separate/adaml21e-4-vs-adaml2masked5e-4/probe/n}{5}
\pndef{e13d/cifar100-20t/er/separate/adaml21e-4-vs-adaml2masked5e-4/probe/p}{0.014}
\pndef{e13d/cifar100-20t/er/separate/adaml21e-4-vs-adaml2masked5e-4/probe/wins}{5/5}
\pndef{e13d/cifar100-20t/er/separate/adaml21e-4-vs-adamw0.05/acc/ci}{[$-$4.8, $-$3.3]}
\pndef{e13d/cifar100-20t/er/separate/adaml21e-4-vs-adamw0.05/acc/diff}{$-$4.1}
\pndef{e13d/cifar100-20t/er/separate/adaml21e-4-vs-adamw0.05/acc/hw}{0.8}
\pndef{e13d/cifar100-20t/er/separate/adaml21e-4-vs-adamw0.05/acc/n}{5}
\pndef{e13d/cifar100-20t/er/separate/adaml21e-4-vs-adamw0.05/acc/p}{$<$0.001}
\pndef{e13d/cifar100-20t/er/separate/adaml21e-4-vs-adamw0.05/acc/wins}{0/5}
\pndef{e13d/cifar100-20t/er/separate/adaml21e-4-vs-adamw0.05/probe/ci}{[$-$3.6, $-$1.6]}
\pndef{e13d/cifar100-20t/er/separate/adaml21e-4-vs-adamw0.05/probe/diff}{$-$2.6}
\pndef{e13d/cifar100-20t/er/separate/adaml21e-4-vs-adamw0.05/probe/hw}{1.0}
\pndef{e13d/cifar100-20t/er/separate/adaml21e-4-vs-adamw0.05/probe/n}{5}
\pndef{e13d/cifar100-20t/er/separate/adaml21e-4-vs-adamw0.05/probe/p}{0.002}
\pndef{e13d/cifar100-20t/er/separate/adaml21e-4-vs-adamw0.05/probe/wins}{0/5}
\pndef{e13d/cifar100-20t/er/separate/adaml21e-4-vs-sgd1e-4/acc/ci}{[$-$6.7, $-$3.6]}
\pndef{e13d/cifar100-20t/er/separate/adaml21e-4-vs-sgd1e-4/acc/diff}{$-$5.1}
\pndef{e13d/cifar100-20t/er/separate/adaml21e-4-vs-sgd1e-4/acc/hw}{1.5}
\pndef{e13d/cifar100-20t/er/separate/adaml21e-4-vs-sgd1e-4/acc/n}{5}
\pndef{e13d/cifar100-20t/er/separate/adaml21e-4-vs-sgd1e-4/acc/p}{$<$0.001}
\pndef{e13d/cifar100-20t/er/separate/adaml21e-4-vs-sgd1e-4/acc/wins}{0/5}
\pndef{e13d/cifar100-20t/er/separate/adaml21e-4-vs-sgd1e-4/probe/ci}{[$-$3.3, $+$0.1]}
\pndef{e13d/cifar100-20t/er/separate/adaml21e-4-vs-sgd1e-4/probe/diff}{$-$1.6}
\pndef{e13d/cifar100-20t/er/separate/adaml21e-4-vs-sgd1e-4/probe/hw}{1.7}
\pndef{e13d/cifar100-20t/er/separate/adaml21e-4-vs-sgd1e-4/probe/n}{5}
\pndef{e13d/cifar100-20t/er/separate/adaml21e-4-vs-sgd1e-4/probe/p}{0.055}
\pndef{e13d/cifar100-20t/er/separate/adaml21e-4-vs-sgd1e-4/probe/wins}{1/5}
\pndef{e13d/cifar100-20t/er/separate/adaml25e-4-vs-adam0/acc/ci}{[$-$13.6, $-$10.6]}
\pndef{e13d/cifar100-20t/er/separate/adaml25e-4-vs-adam0/acc/diff}{$-$12.1}
\pndef{e13d/cifar100-20t/er/separate/adaml25e-4-vs-adam0/acc/hw}{1.5}
\pndef{e13d/cifar100-20t/er/separate/adaml25e-4-vs-adam0/acc/n}{5}
\pndef{e13d/cifar100-20t/er/separate/adaml25e-4-vs-adam0/acc/p}{$<$0.001}
\pndef{e13d/cifar100-20t/er/separate/adaml25e-4-vs-adam0/acc/wins}{0/5}
\pndef{e13d/cifar100-20t/er/separate/adaml25e-4-vs-adam0/probe/ci}{[$-$8.5, $-$6.5]}
\pndef{e13d/cifar100-20t/er/separate/adaml25e-4-vs-adam0/probe/diff}{$-$7.5}
\pndef{e13d/cifar100-20t/er/separate/adaml25e-4-vs-adam0/probe/hw}{1.0}
\pndef{e13d/cifar100-20t/er/separate/adaml25e-4-vs-adam0/probe/n}{5}
\pndef{e13d/cifar100-20t/er/separate/adaml25e-4-vs-adam0/probe/p}{$<$0.001}
\pndef{e13d/cifar100-20t/er/separate/adaml25e-4-vs-adam0/probe/wins}{0/5}
\pndef{e13d/cifar100-20t/er/separate/adaml25e-4-vs-adaml21e-4/acc/ci}{[$-$9.4, $-$6.1]}
\pndef{e13d/cifar100-20t/er/separate/adaml25e-4-vs-adaml21e-4/acc/diff}{$-$7.7}
\pndef{e13d/cifar100-20t/er/separate/adaml25e-4-vs-adaml21e-4/acc/hw}{1.7}
\pndef{e13d/cifar100-20t/er/separate/adaml25e-4-vs-adaml21e-4/acc/n}{5}
\pndef{e13d/cifar100-20t/er/separate/adaml25e-4-vs-adaml21e-4/acc/p}{$<$0.001}
\pndef{e13d/cifar100-20t/er/separate/adaml25e-4-vs-adaml21e-4/acc/wins}{0/5}
\pndef{e13d/cifar100-20t/er/separate/adaml25e-4-vs-adaml21e-4/probe/ci}{[$-$5.8, $-$3.9]}
\pndef{e13d/cifar100-20t/er/separate/adaml25e-4-vs-adaml21e-4/probe/diff}{$-$4.8}
\pndef{e13d/cifar100-20t/er/separate/adaml25e-4-vs-adaml21e-4/probe/hw}{1.0}
\pndef{e13d/cifar100-20t/er/separate/adaml25e-4-vs-adaml21e-4/probe/n}{5}
\pndef{e13d/cifar100-20t/er/separate/adaml25e-4-vs-adaml21e-4/probe/p}{$<$0.001}
\pndef{e13d/cifar100-20t/er/separate/adaml25e-4-vs-adaml21e-4/probe/wins}{0/5}
\pndef{e13d/cifar100-20t/er/separate/adaml25e-4-vs-adaml2masked5e-4/acc/ci}{[$-$6.2, $-$3.8]}
\pndef{e13d/cifar100-20t/er/separate/adaml25e-4-vs-adaml2masked5e-4/acc/diff}{$-$5.0}
\pndef{e13d/cifar100-20t/er/separate/adaml25e-4-vs-adaml2masked5e-4/acc/hw}{1.2}
\pndef{e13d/cifar100-20t/er/separate/adaml25e-4-vs-adaml2masked5e-4/acc/n}{5}
\pndef{e13d/cifar100-20t/er/separate/adaml25e-4-vs-adaml2masked5e-4/acc/p}{$<$0.001}
\pndef{e13d/cifar100-20t/er/separate/adaml25e-4-vs-adaml2masked5e-4/acc/wins}{0/5}
\pndef{e13d/cifar100-20t/er/separate/adaml25e-4-vs-adaml2masked5e-4/probe/ci}{[$-$4.3, $-$2.8]}
\pndef{e13d/cifar100-20t/er/separate/adaml25e-4-vs-adaml2masked5e-4/probe/diff}{$-$3.6}
\pndef{e13d/cifar100-20t/er/separate/adaml25e-4-vs-adaml2masked5e-4/probe/hw}{0.7}
\pndef{e13d/cifar100-20t/er/separate/adaml25e-4-vs-adaml2masked5e-4/probe/n}{5}
\pndef{e13d/cifar100-20t/er/separate/adaml25e-4-vs-adaml2masked5e-4/probe/p}{$<$0.001}
\pndef{e13d/cifar100-20t/er/separate/adaml25e-4-vs-adaml2masked5e-4/probe/wins}{0/5}
\pndef{e13d/cifar100-20t/er/separate/adaml25e-4-vs-adamw0.05/acc/ci}{[$-$13.4, $-$10.2]}
\pndef{e13d/cifar100-20t/er/separate/adaml25e-4-vs-adamw0.05/acc/diff}{$-$11.8}
\pndef{e13d/cifar100-20t/er/separate/adaml25e-4-vs-adamw0.05/acc/hw}{1.6}
\pndef{e13d/cifar100-20t/er/separate/adaml25e-4-vs-adamw0.05/acc/n}{5}
\pndef{e13d/cifar100-20t/er/separate/adaml25e-4-vs-adamw0.05/acc/p}{$<$0.001}
\pndef{e13d/cifar100-20t/er/separate/adaml25e-4-vs-adamw0.05/acc/wins}{0/5}
\pndef{e13d/cifar100-20t/er/separate/adaml25e-4-vs-adamw0.05/probe/ci}{[$-$8.1, $-$6.7]}
\pndef{e13d/cifar100-20t/er/separate/adaml25e-4-vs-adamw0.05/probe/diff}{$-$7.4}
\pndef{e13d/cifar100-20t/er/separate/adaml25e-4-vs-adamw0.05/probe/hw}{0.7}
\pndef{e13d/cifar100-20t/er/separate/adaml25e-4-vs-adamw0.05/probe/n}{5}
\pndef{e13d/cifar100-20t/er/separate/adaml25e-4-vs-adamw0.05/probe/p}{$<$0.001}
\pndef{e13d/cifar100-20t/er/separate/adaml25e-4-vs-adamw0.05/probe/wins}{0/5}
\pndef{e13d/cifar100-20t/er/separate/adaml25e-4-vs-sgd1e-4/acc/ci}{[$-$14.1, $-$11.6]}
\pndef{e13d/cifar100-20t/er/separate/adaml25e-4-vs-sgd1e-4/acc/diff}{$-$12.9}
\pndef{e13d/cifar100-20t/er/separate/adaml25e-4-vs-sgd1e-4/acc/hw}{1.2}
\pndef{e13d/cifar100-20t/er/separate/adaml25e-4-vs-sgd1e-4/acc/n}{5}
\pndef{e13d/cifar100-20t/er/separate/adaml25e-4-vs-sgd1e-4/acc/p}{$<$0.001}
\pndef{e13d/cifar100-20t/er/separate/adaml25e-4-vs-sgd1e-4/acc/wins}{0/5}
\pndef{e13d/cifar100-20t/er/separate/adaml25e-4-vs-sgd1e-4/probe/ci}{[$-$7.6, $-$5.3]}
\pndef{e13d/cifar100-20t/er/separate/adaml25e-4-vs-sgd1e-4/probe/diff}{$-$6.5}
\pndef{e13d/cifar100-20t/er/separate/adaml25e-4-vs-sgd1e-4/probe/hw}{1.1}
\pndef{e13d/cifar100-20t/er/separate/adaml25e-4-vs-sgd1e-4/probe/n}{5}
\pndef{e13d/cifar100-20t/er/separate/adaml25e-4-vs-sgd1e-4/probe/p}{$<$0.001}
\pndef{e13d/cifar100-20t/er/separate/adaml25e-4-vs-sgd1e-4/probe/wins}{0/5}
\pndef{e13d/cifar100-20t/er/separate/adaml2masked5e-4-vs-adam0/acc/ci}{[$-$8.0, $-$6.2]}
\pndef{e13d/cifar100-20t/er/separate/adaml2masked5e-4-vs-adam0/acc/diff}{$-$7.1}
\pndef{e13d/cifar100-20t/er/separate/adaml2masked5e-4-vs-adam0/acc/hw}{0.9}
\pndef{e13d/cifar100-20t/er/separate/adaml2masked5e-4-vs-adam0/acc/n}{5}
\pndef{e13d/cifar100-20t/er/separate/adaml2masked5e-4-vs-adam0/acc/p}{$<$0.001}
\pndef{e13d/cifar100-20t/er/separate/adaml2masked5e-4-vs-adam0/acc/wins}{0/5}
\pndef{e13d/cifar100-20t/er/separate/adaml2masked5e-4-vs-adam0/probe/ci}{[$-$4.6, $-$3.2]}
\pndef{e13d/cifar100-20t/er/separate/adaml2masked5e-4-vs-adam0/probe/diff}{$-$3.9}
\pndef{e13d/cifar100-20t/er/separate/adaml2masked5e-4-vs-adam0/probe/hw}{0.7}
\pndef{e13d/cifar100-20t/er/separate/adaml2masked5e-4-vs-adam0/probe/n}{5}
\pndef{e13d/cifar100-20t/er/separate/adaml2masked5e-4-vs-adam0/probe/p}{$<$0.001}
\pndef{e13d/cifar100-20t/er/separate/adaml2masked5e-4-vs-adam0/probe/wins}{0/5}
\pndef{e13d/cifar100-20t/er/separate/adaml2masked5e-4-vs-adaml21e-4/acc/ci}{[$-$3.8, $-$1.7]}
\pndef{e13d/cifar100-20t/er/separate/adaml2masked5e-4-vs-adaml21e-4/acc/diff}{$-$2.8}
\pndef{e13d/cifar100-20t/er/separate/adaml2masked5e-4-vs-adaml21e-4/acc/hw}{1.1}
\pndef{e13d/cifar100-20t/er/separate/adaml2masked5e-4-vs-adaml21e-4/acc/n}{5}
\pndef{e13d/cifar100-20t/er/separate/adaml2masked5e-4-vs-adaml21e-4/acc/p}{0.002}
\pndef{e13d/cifar100-20t/er/separate/adaml2masked5e-4-vs-adaml21e-4/acc/wins}{0/5}
\pndef{e13d/cifar100-20t/er/separate/adaml2masked5e-4-vs-adaml21e-4/probe/ci}{[$-$2.1, $-$0.4]}
\pndef{e13d/cifar100-20t/er/separate/adaml2masked5e-4-vs-adaml21e-4/probe/diff}{$-$1.2}
\pndef{e13d/cifar100-20t/er/separate/adaml2masked5e-4-vs-adaml21e-4/probe/hw}{0.8}
\pndef{e13d/cifar100-20t/er/separate/adaml2masked5e-4-vs-adaml21e-4/probe/n}{5}
\pndef{e13d/cifar100-20t/er/separate/adaml2masked5e-4-vs-adaml21e-4/probe/p}{0.014}
\pndef{e13d/cifar100-20t/er/separate/adaml2masked5e-4-vs-adaml21e-4/probe/wins}{0/5}
\pndef{e13d/cifar100-20t/er/separate/adaml2masked5e-4-vs-adaml25e-4/acc/ci}{[$+$3.8, $+$6.2]}
\pndef{e13d/cifar100-20t/er/separate/adaml2masked5e-4-vs-adaml25e-4/acc/diff}{$+$5.0}
\pndef{e13d/cifar100-20t/er/separate/adaml2masked5e-4-vs-adaml25e-4/acc/hw}{1.2}
\pndef{e13d/cifar100-20t/er/separate/adaml2masked5e-4-vs-adaml25e-4/acc/n}{5}
\pndef{e13d/cifar100-20t/er/separate/adaml2masked5e-4-vs-adaml25e-4/acc/p}{$<$0.001}
\pndef{e13d/cifar100-20t/er/separate/adaml2masked5e-4-vs-adaml25e-4/acc/wins}{5/5}
\pndef{e13d/cifar100-20t/er/separate/adaml2masked5e-4-vs-adaml25e-4/probe/ci}{[$+$2.8, $+$4.3]}
\pndef{e13d/cifar100-20t/er/separate/adaml2masked5e-4-vs-adaml25e-4/probe/diff}{$+$3.6}
\pndef{e13d/cifar100-20t/er/separate/adaml2masked5e-4-vs-adaml25e-4/probe/hw}{0.7}
\pndef{e13d/cifar100-20t/er/separate/adaml2masked5e-4-vs-adaml25e-4/probe/n}{5}
\pndef{e13d/cifar100-20t/er/separate/adaml2masked5e-4-vs-adaml25e-4/probe/p}{$<$0.001}
\pndef{e13d/cifar100-20t/er/separate/adaml2masked5e-4-vs-adaml25e-4/probe/wins}{5/5}
\pndef{e13d/cifar100-20t/er/separate/adaml2masked5e-4-vs-adamw0.05/acc/ci}{[$-$7.6, $-$6.0]}
\pndef{e13d/cifar100-20t/er/separate/adaml2masked5e-4-vs-adamw0.05/acc/diff}{$-$6.8}
\pndef{e13d/cifar100-20t/er/separate/adaml2masked5e-4-vs-adamw0.05/acc/hw}{0.8}
\pndef{e13d/cifar100-20t/er/separate/adaml2masked5e-4-vs-adamw0.05/acc/n}{5}
\pndef{e13d/cifar100-20t/er/separate/adaml2masked5e-4-vs-adamw0.05/acc/p}{$<$0.001}
\pndef{e13d/cifar100-20t/er/separate/adaml2masked5e-4-vs-adamw0.05/acc/wins}{0/5}
\pndef{e13d/cifar100-20t/er/separate/adaml2masked5e-4-vs-adamw0.05/probe/ci}{[$-$4.4, $-$3.3]}
\pndef{e13d/cifar100-20t/er/separate/adaml2masked5e-4-vs-adamw0.05/probe/diff}{$-$3.8}
\pndef{e13d/cifar100-20t/er/separate/adaml2masked5e-4-vs-adamw0.05/probe/hw}{0.6}
\pndef{e13d/cifar100-20t/er/separate/adaml2masked5e-4-vs-adamw0.05/probe/n}{5}
\pndef{e13d/cifar100-20t/er/separate/adaml2masked5e-4-vs-adamw0.05/probe/p}{$<$0.001}
\pndef{e13d/cifar100-20t/er/separate/adaml2masked5e-4-vs-adamw0.05/probe/wins}{0/5}
\pndef{e13d/cifar100-20t/er/separate/adaml2masked5e-4-vs-sgd1e-4/acc/ci}{[$-$9.3, $-$6.4]}
\pndef{e13d/cifar100-20t/er/separate/adaml2masked5e-4-vs-sgd1e-4/acc/diff}{$-$7.9}
\pndef{e13d/cifar100-20t/er/separate/adaml2masked5e-4-vs-sgd1e-4/acc/hw}{1.5}
\pndef{e13d/cifar100-20t/er/separate/adaml2masked5e-4-vs-sgd1e-4/acc/n}{5}
\pndef{e13d/cifar100-20t/er/separate/adaml2masked5e-4-vs-sgd1e-4/acc/p}{$<$0.001}
\pndef{e13d/cifar100-20t/er/separate/adaml2masked5e-4-vs-sgd1e-4/acc/wins}{0/5}
\pndef{e13d/cifar100-20t/er/separate/adaml2masked5e-4-vs-sgd1e-4/probe/ci}{[$-$4.2, $-$1.5]}
\pndef{e13d/cifar100-20t/er/separate/adaml2masked5e-4-vs-sgd1e-4/probe/diff}{$-$2.9}
\pndef{e13d/cifar100-20t/er/separate/adaml2masked5e-4-vs-sgd1e-4/probe/hw}{1.4}
\pndef{e13d/cifar100-20t/er/separate/adaml2masked5e-4-vs-sgd1e-4/probe/n}{5}
\pndef{e13d/cifar100-20t/er/separate/adaml2masked5e-4-vs-sgd1e-4/probe/p}{0.004}
\pndef{e13d/cifar100-20t/er/separate/adaml2masked5e-4-vs-sgd1e-4/probe/wins}{0/5}
\pndef{e13d/cifar100-20t/er/separate/adamw0.05-vs-adam0/acc/ci}{[$-$0.7, $+$0.1]}
\pndef{e13d/cifar100-20t/er/separate/adamw0.05-vs-adam0/acc/diff}{$-$0.3}
\pndef{e13d/cifar100-20t/er/separate/adamw0.05-vs-adam0/acc/hw}{0.4}
\pndef{e13d/cifar100-20t/er/separate/adamw0.05-vs-adam0/acc/n}{5}
\pndef{e13d/cifar100-20t/er/separate/adamw0.05-vs-adam0/acc/p}{0.105}
\pndef{e13d/cifar100-20t/er/separate/adamw0.05-vs-adam0/acc/wins}{1/5}
\pndef{e13d/cifar100-20t/er/separate/adamw0.05-vs-adam0/probe/ci}{[$-$0.5, $+$0.3]}
\pndef{e13d/cifar100-20t/er/separate/adamw0.05-vs-adam0/probe/diff}{$-$0.1}
\pndef{e13d/cifar100-20t/er/separate/adamw0.05-vs-adam0/probe/hw}{0.4}
\pndef{e13d/cifar100-20t/er/separate/adamw0.05-vs-adam0/probe/n}{5}
\pndef{e13d/cifar100-20t/er/separate/adamw0.05-vs-adam0/probe/p}{0.660}
\pndef{e13d/cifar100-20t/er/separate/adamw0.05-vs-adam0/probe/wins}{2/5}
\pndef{e13d/cifar100-20t/er/separate/adamw0.05-vs-adaml21e-4/acc/ci}{[$+$3.3, $+$4.8]}
\pndef{e13d/cifar100-20t/er/separate/adamw0.05-vs-adaml21e-4/acc/diff}{$+$4.1}
\pndef{e13d/cifar100-20t/er/separate/adamw0.05-vs-adaml21e-4/acc/hw}{0.8}
\pndef{e13d/cifar100-20t/er/separate/adamw0.05-vs-adaml21e-4/acc/n}{5}
\pndef{e13d/cifar100-20t/er/separate/adamw0.05-vs-adaml21e-4/acc/p}{$<$0.001}
\pndef{e13d/cifar100-20t/er/separate/adamw0.05-vs-adaml21e-4/acc/wins}{5/5}
\pndef{e13d/cifar100-20t/er/separate/adamw0.05-vs-adaml21e-4/probe/ci}{[$+$1.6, $+$3.6]}
\pndef{e13d/cifar100-20t/er/separate/adamw0.05-vs-adaml21e-4/probe/diff}{$+$2.6}
\pndef{e13d/cifar100-20t/er/separate/adamw0.05-vs-adaml21e-4/probe/hw}{1.0}
\pndef{e13d/cifar100-20t/er/separate/adamw0.05-vs-adaml21e-4/probe/n}{5}
\pndef{e13d/cifar100-20t/er/separate/adamw0.05-vs-adaml21e-4/probe/p}{0.002}
\pndef{e13d/cifar100-20t/er/separate/adamw0.05-vs-adaml21e-4/probe/wins}{5/5}
\pndef{e13d/cifar100-20t/er/separate/adamw0.05-vs-adaml25e-4/acc/ci}{[$+$10.2, $+$13.4]}
\pndef{e13d/cifar100-20t/er/separate/adamw0.05-vs-adaml25e-4/acc/diff}{$+$11.8}
\pndef{e13d/cifar100-20t/er/separate/adamw0.05-vs-adaml25e-4/acc/hw}{1.6}
\pndef{e13d/cifar100-20t/er/separate/adamw0.05-vs-adaml25e-4/acc/n}{5}
\pndef{e13d/cifar100-20t/er/separate/adamw0.05-vs-adaml25e-4/acc/p}{$<$0.001}
\pndef{e13d/cifar100-20t/er/separate/adamw0.05-vs-adaml25e-4/acc/wins}{5/5}
\pndef{e13d/cifar100-20t/er/separate/adamw0.05-vs-adaml25e-4/probe/ci}{[$+$6.7, $+$8.1]}
\pndef{e13d/cifar100-20t/er/separate/adamw0.05-vs-adaml25e-4/probe/diff}{$+$7.4}
\pndef{e13d/cifar100-20t/er/separate/adamw0.05-vs-adaml25e-4/probe/hw}{0.7}
\pndef{e13d/cifar100-20t/er/separate/adamw0.05-vs-adaml25e-4/probe/n}{5}
\pndef{e13d/cifar100-20t/er/separate/adamw0.05-vs-adaml25e-4/probe/p}{$<$0.001}
\pndef{e13d/cifar100-20t/er/separate/adamw0.05-vs-adaml25e-4/probe/wins}{5/5}
\pndef{e13d/cifar100-20t/er/separate/adamw0.05-vs-adaml2masked5e-4/acc/ci}{[$+$6.0, $+$7.6]}
\pndef{e13d/cifar100-20t/er/separate/adamw0.05-vs-adaml2masked5e-4/acc/diff}{$+$6.8}
\pndef{e13d/cifar100-20t/er/separate/adamw0.05-vs-adaml2masked5e-4/acc/hw}{0.8}
\pndef{e13d/cifar100-20t/er/separate/adamw0.05-vs-adaml2masked5e-4/acc/n}{5}
\pndef{e13d/cifar100-20t/er/separate/adamw0.05-vs-adaml2masked5e-4/acc/p}{$<$0.001}
\pndef{e13d/cifar100-20t/er/separate/adamw0.05-vs-adaml2masked5e-4/acc/wins}{5/5}
\pndef{e13d/cifar100-20t/er/separate/adamw0.05-vs-adaml2masked5e-4/probe/ci}{[$+$3.3, $+$4.4]}
\pndef{e13d/cifar100-20t/er/separate/adamw0.05-vs-adaml2masked5e-4/probe/diff}{$+$3.8}
\pndef{e13d/cifar100-20t/er/separate/adamw0.05-vs-adaml2masked5e-4/probe/hw}{0.6}
\pndef{e13d/cifar100-20t/er/separate/adamw0.05-vs-adaml2masked5e-4/probe/n}{5}
\pndef{e13d/cifar100-20t/er/separate/adamw0.05-vs-adaml2masked5e-4/probe/p}{$<$0.001}
\pndef{e13d/cifar100-20t/er/separate/adamw0.05-vs-adaml2masked5e-4/probe/wins}{5/5}
\pndef{e13d/cifar100-20t/er/separate/adamw0.05-vs-sgd1e-4/acc/ci}{[$-$2.2, $+$0.1]}
\pndef{e13d/cifar100-20t/er/separate/adamw0.05-vs-sgd1e-4/acc/diff}{$-$1.1}
\pndef{e13d/cifar100-20t/er/separate/adamw0.05-vs-sgd1e-4/acc/hw}{1.2}
\pndef{e13d/cifar100-20t/er/separate/adamw0.05-vs-sgd1e-4/acc/n}{5}
\pndef{e13d/cifar100-20t/er/separate/adamw0.05-vs-sgd1e-4/acc/p}{0.063}
\pndef{e13d/cifar100-20t/er/separate/adamw0.05-vs-sgd1e-4/acc/wins}{1/5}
\pndef{e13d/cifar100-20t/er/separate/adamw0.05-vs-sgd1e-4/probe/ci}{[$-$0.1, $+$2.0]}
\pndef{e13d/cifar100-20t/er/separate/adamw0.05-vs-sgd1e-4/probe/diff}{$+$1.0}
\pndef{e13d/cifar100-20t/er/separate/adamw0.05-vs-sgd1e-4/probe/hw}{1.0}
\pndef{e13d/cifar100-20t/er/separate/adamw0.05-vs-sgd1e-4/probe/n}{5}
\pndef{e13d/cifar100-20t/er/separate/adamw0.05-vs-sgd1e-4/probe/p}{0.061}
\pndef{e13d/cifar100-20t/er/separate/adamw0.05-vs-sgd1e-4/probe/wins}{5/5}
\pndef{e13d/cifar100-20t/er/shared/adaml21e-3-vs-adam0/acc/ci}{[$-$18.2, $-$15.1]}
\pndef{e13d/cifar100-20t/er/shared/adaml21e-3-vs-adam0/acc/diff}{$-$16.6}
\pndef{e13d/cifar100-20t/er/shared/adaml21e-3-vs-adam0/acc/hw}{1.6}
\pndef{e13d/cifar100-20t/er/shared/adaml21e-3-vs-adam0/acc/n}{5}
\pndef{e13d/cifar100-20t/er/shared/adaml21e-3-vs-adam0/acc/p}{$<$0.001}
\pndef{e13d/cifar100-20t/er/shared/adaml21e-3-vs-adam0/acc/wins}{0/5}
\pndef{e13d/cifar100-20t/er/shared/adaml21e-3-vs-adam0/probe/ci}{[$-$11.8, $-$10.2]}
\pndef{e13d/cifar100-20t/er/shared/adaml21e-3-vs-adam0/probe/diff}{$-$11.0}
\pndef{e13d/cifar100-20t/er/shared/adaml21e-3-vs-adam0/probe/hw}{0.8}
\pndef{e13d/cifar100-20t/er/shared/adaml21e-3-vs-adam0/probe/n}{5}
\pndef{e13d/cifar100-20t/er/shared/adaml21e-3-vs-adam0/probe/p}{$<$0.001}
\pndef{e13d/cifar100-20t/er/shared/adaml21e-3-vs-adam0/probe/wins}{0/5}
\pndef{e13d/cifar100-20t/er/shared/adaml21e-3-vs-adaml21e-4/acc/ci}{[$-$14.4, $-$10.5]}
\pndef{e13d/cifar100-20t/er/shared/adaml21e-3-vs-adaml21e-4/acc/diff}{$-$12.5}
\pndef{e13d/cifar100-20t/er/shared/adaml21e-3-vs-adaml21e-4/acc/hw}{2.0}
\pndef{e13d/cifar100-20t/er/shared/adaml21e-3-vs-adaml21e-4/acc/n}{5}
\pndef{e13d/cifar100-20t/er/shared/adaml21e-3-vs-adaml21e-4/acc/p}{$<$0.001}
\pndef{e13d/cifar100-20t/er/shared/adaml21e-3-vs-adaml21e-4/acc/wins}{0/5}
\pndef{e13d/cifar100-20t/er/shared/adaml21e-3-vs-adaml21e-4/probe/ci}{[$-$9.1, $-$7.9]}
\pndef{e13d/cifar100-20t/er/shared/adaml21e-3-vs-adaml21e-4/probe/diff}{$-$8.5}
\pndef{e13d/cifar100-20t/er/shared/adaml21e-3-vs-adaml21e-4/probe/hw}{0.6}
\pndef{e13d/cifar100-20t/er/shared/adaml21e-3-vs-adaml21e-4/probe/n}{5}
\pndef{e13d/cifar100-20t/er/shared/adaml21e-3-vs-adaml21e-4/probe/p}{$<$0.001}
\pndef{e13d/cifar100-20t/er/shared/adaml21e-3-vs-adaml21e-4/probe/wins}{0/5}
\pndef{e13d/cifar100-20t/er/shared/adaml21e-3-vs-adaml21e-5/acc/ci}{[$-$16.4, $-$13.6]}
\pndef{e13d/cifar100-20t/er/shared/adaml21e-3-vs-adaml21e-5/acc/diff}{$-$15.0}
\pndef{e13d/cifar100-20t/er/shared/adaml21e-3-vs-adaml21e-5/acc/hw}{1.4}
\pndef{e13d/cifar100-20t/er/shared/adaml21e-3-vs-adaml21e-5/acc/n}{5}
\pndef{e13d/cifar100-20t/er/shared/adaml21e-3-vs-adaml21e-5/acc/p}{$<$0.001}
\pndef{e13d/cifar100-20t/er/shared/adaml21e-3-vs-adaml21e-5/acc/wins}{0/5}
\pndef{e13d/cifar100-20t/er/shared/adaml21e-3-vs-adaml21e-5/probe/ci}{[$-$10.6, $-$9.6]}
\pndef{e13d/cifar100-20t/er/shared/adaml21e-3-vs-adaml21e-5/probe/diff}{$-$10.1}
\pndef{e13d/cifar100-20t/er/shared/adaml21e-3-vs-adaml21e-5/probe/hw}{0.5}
\pndef{e13d/cifar100-20t/er/shared/adaml21e-3-vs-adaml21e-5/probe/n}{5}
\pndef{e13d/cifar100-20t/er/shared/adaml21e-3-vs-adaml21e-5/probe/p}{$<$0.001}
\pndef{e13d/cifar100-20t/er/shared/adaml21e-3-vs-adaml21e-5/probe/wins}{0/5}
\pndef{e13d/cifar100-20t/er/shared/adaml21e-3-vs-adaml23e-5/acc/ci}{[$-$15.8, $-$12.8]}
\pndef{e13d/cifar100-20t/er/shared/adaml21e-3-vs-adaml23e-5/acc/diff}{$-$14.3}
\pndef{e13d/cifar100-20t/er/shared/adaml21e-3-vs-adaml23e-5/acc/hw}{1.5}
\pndef{e13d/cifar100-20t/er/shared/adaml21e-3-vs-adaml23e-5/acc/n}{5}
\pndef{e13d/cifar100-20t/er/shared/adaml21e-3-vs-adaml23e-5/acc/p}{$<$0.001}
\pndef{e13d/cifar100-20t/er/shared/adaml21e-3-vs-adaml23e-5/acc/wins}{0/5}
\pndef{e13d/cifar100-20t/er/shared/adaml21e-3-vs-adaml23e-5/probe/ci}{[$-$10.3, $-$8.9]}
\pndef{e13d/cifar100-20t/er/shared/adaml21e-3-vs-adaml23e-5/probe/diff}{$-$9.6}
\pndef{e13d/cifar100-20t/er/shared/adaml21e-3-vs-adaml23e-5/probe/hw}{0.7}
\pndef{e13d/cifar100-20t/er/shared/adaml21e-3-vs-adaml23e-5/probe/n}{5}
\pndef{e13d/cifar100-20t/er/shared/adaml21e-3-vs-adaml23e-5/probe/p}{$<$0.001}
\pndef{e13d/cifar100-20t/er/shared/adaml21e-3-vs-adaml23e-5/probe/wins}{0/5}
\pndef{e13d/cifar100-20t/er/shared/adaml21e-3-vs-adaml25e-4/acc/ci}{[$-$6.9, $-$3.8]}
\pndef{e13d/cifar100-20t/er/shared/adaml21e-3-vs-adaml25e-4/acc/diff}{$-$5.3}
\pndef{e13d/cifar100-20t/er/shared/adaml21e-3-vs-adaml25e-4/acc/hw}{1.6}
\pndef{e13d/cifar100-20t/er/shared/adaml21e-3-vs-adaml25e-4/acc/n}{5}
\pndef{e13d/cifar100-20t/er/shared/adaml21e-3-vs-adaml25e-4/acc/p}{$<$0.001}
\pndef{e13d/cifar100-20t/er/shared/adaml21e-3-vs-adaml25e-4/acc/wins}{0/5}
\pndef{e13d/cifar100-20t/er/shared/adaml21e-3-vs-adaml25e-4/probe/ci}{[$-$5.3, $-$2.8]}
\pndef{e13d/cifar100-20t/er/shared/adaml21e-3-vs-adaml25e-4/probe/diff}{$-$4.0}
\pndef{e13d/cifar100-20t/er/shared/adaml21e-3-vs-adaml25e-4/probe/hw}{1.3}
\pndef{e13d/cifar100-20t/er/shared/adaml21e-3-vs-adaml25e-4/probe/n}{5}
\pndef{e13d/cifar100-20t/er/shared/adaml21e-3-vs-adaml25e-4/probe/p}{$<$0.001}
\pndef{e13d/cifar100-20t/er/shared/adaml21e-3-vs-adaml25e-4/probe/wins}{0/5}
\pndef{e13d/cifar100-20t/er/shared/adaml21e-3-vs-adaml2masked5e-4/acc/ci}{[$-$11.7, $-$8.6]}
\pndef{e13d/cifar100-20t/er/shared/adaml21e-3-vs-adaml2masked5e-4/acc/diff}{$-$10.1}
\pndef{e13d/cifar100-20t/er/shared/adaml21e-3-vs-adaml2masked5e-4/acc/hw}{1.6}
\pndef{e13d/cifar100-20t/er/shared/adaml21e-3-vs-adaml2masked5e-4/acc/n}{5}
\pndef{e13d/cifar100-20t/er/shared/adaml21e-3-vs-adaml2masked5e-4/acc/p}{$<$0.001}
\pndef{e13d/cifar100-20t/er/shared/adaml21e-3-vs-adaml2masked5e-4/acc/wins}{0/5}
\pndef{e13d/cifar100-20t/er/shared/adaml21e-3-vs-adaml2masked5e-4/probe/ci}{[$-$8.2, $-$6.7]}
\pndef{e13d/cifar100-20t/er/shared/adaml21e-3-vs-adaml2masked5e-4/probe/diff}{$-$7.4}
\pndef{e13d/cifar100-20t/er/shared/adaml21e-3-vs-adaml2masked5e-4/probe/hw}{0.8}
\pndef{e13d/cifar100-20t/er/shared/adaml21e-3-vs-adaml2masked5e-4/probe/n}{5}
\pndef{e13d/cifar100-20t/er/shared/adaml21e-3-vs-adaml2masked5e-4/probe/p}{$<$0.001}
\pndef{e13d/cifar100-20t/er/shared/adaml21e-3-vs-adaml2masked5e-4/probe/wins}{0/5}
\pndef{e13d/cifar100-20t/er/shared/adaml21e-3-vs-adamw0.05/acc/ci}{[$-$17.9, $-$15.9]}
\pndef{e13d/cifar100-20t/er/shared/adaml21e-3-vs-adamw0.05/acc/diff}{$-$16.9}
\pndef{e13d/cifar100-20t/er/shared/adaml21e-3-vs-adamw0.05/acc/hw}{1.0}
\pndef{e13d/cifar100-20t/er/shared/adaml21e-3-vs-adamw0.05/acc/n}{5}
\pndef{e13d/cifar100-20t/er/shared/adaml21e-3-vs-adamw0.05/acc/p}{$<$0.001}
\pndef{e13d/cifar100-20t/er/shared/adaml21e-3-vs-adamw0.05/acc/wins}{0/5}
\pndef{e13d/cifar100-20t/er/shared/adaml21e-3-vs-adamw0.05/probe/ci}{[$-$11.8, $-$10.7]}
\pndef{e13d/cifar100-20t/er/shared/adaml21e-3-vs-adamw0.05/probe/diff}{$-$11.2}
\pndef{e13d/cifar100-20t/er/shared/adaml21e-3-vs-adamw0.05/probe/hw}{0.6}
\pndef{e13d/cifar100-20t/er/shared/adaml21e-3-vs-adamw0.05/probe/n}{5}
\pndef{e13d/cifar100-20t/er/shared/adaml21e-3-vs-adamw0.05/probe/p}{$<$0.001}
\pndef{e13d/cifar100-20t/er/shared/adaml21e-3-vs-adamw0.05/probe/wins}{0/5}
\pndef{e13d/cifar100-20t/er/shared/adaml21e-3-vs-adamw0.1/acc/ci}{[$-$18.2, $-$15.4]}
\pndef{e13d/cifar100-20t/er/shared/adaml21e-3-vs-adamw0.1/acc/diff}{$-$16.8}
\pndef{e13d/cifar100-20t/er/shared/adaml21e-3-vs-adamw0.1/acc/hw}{1.4}
\pndef{e13d/cifar100-20t/er/shared/adaml21e-3-vs-adamw0.1/acc/n}{5}
\pndef{e13d/cifar100-20t/er/shared/adaml21e-3-vs-adamw0.1/acc/p}{$<$0.001}
\pndef{e13d/cifar100-20t/er/shared/adaml21e-3-vs-adamw0.1/acc/wins}{0/5}
\pndef{e13d/cifar100-20t/er/shared/adaml21e-3-vs-adamw0.1/probe/ci}{[$-$11.5, $-$10.8]}
\pndef{e13d/cifar100-20t/er/shared/adaml21e-3-vs-adamw0.1/probe/diff}{$-$11.2}
\pndef{e13d/cifar100-20t/er/shared/adaml21e-3-vs-adamw0.1/probe/hw}{0.3}
\pndef{e13d/cifar100-20t/er/shared/adaml21e-3-vs-adamw0.1/probe/n}{5}
\pndef{e13d/cifar100-20t/er/shared/adaml21e-3-vs-adamw0.1/probe/p}{$<$0.001}
\pndef{e13d/cifar100-20t/er/shared/adaml21e-3-vs-adamw0.1/probe/wins}{0/5}
\pndef{e13d/cifar100-20t/er/shared/adaml21e-3-vs-adamw1e-2/acc/ci}{[$-$17.4, $-$15.3]}
\pndef{e13d/cifar100-20t/er/shared/adaml21e-3-vs-adamw1e-2/acc/diff}{$-$16.3}
\pndef{e13d/cifar100-20t/er/shared/adaml21e-3-vs-adamw1e-2/acc/hw}{1.1}
\pndef{e13d/cifar100-20t/er/shared/adaml21e-3-vs-adamw1e-2/acc/n}{5}
\pndef{e13d/cifar100-20t/er/shared/adaml21e-3-vs-adamw1e-2/acc/p}{$<$0.001}
\pndef{e13d/cifar100-20t/er/shared/adaml21e-3-vs-adamw1e-2/acc/wins}{0/5}
\pndef{e13d/cifar100-20t/er/shared/adaml21e-3-vs-adamw1e-2/probe/ci}{[$-$11.4, $-$10.2]}
\pndef{e13d/cifar100-20t/er/shared/adaml21e-3-vs-adamw1e-2/probe/diff}{$-$10.8}
\pndef{e13d/cifar100-20t/er/shared/adaml21e-3-vs-adamw1e-2/probe/hw}{0.6}
\pndef{e13d/cifar100-20t/er/shared/adaml21e-3-vs-adamw1e-2/probe/n}{5}
\pndef{e13d/cifar100-20t/er/shared/adaml21e-3-vs-adamw1e-2/probe/p}{$<$0.001}
\pndef{e13d/cifar100-20t/er/shared/adaml21e-3-vs-adamw1e-2/probe/wins}{0/5}
\pndef{e13d/cifar100-20t/er/shared/adaml21e-3-vs-adamw1e-3/acc/ci}{[$-$17.9, $-$15.5]}
\pndef{e13d/cifar100-20t/er/shared/adaml21e-3-vs-adamw1e-3/acc/diff}{$-$16.7}
\pndef{e13d/cifar100-20t/er/shared/adaml21e-3-vs-adamw1e-3/acc/hw}{1.2}
\pndef{e13d/cifar100-20t/er/shared/adaml21e-3-vs-adamw1e-3/acc/n}{5}
\pndef{e13d/cifar100-20t/er/shared/adaml21e-3-vs-adamw1e-3/acc/p}{$<$0.001}
\pndef{e13d/cifar100-20t/er/shared/adaml21e-3-vs-adamw1e-3/acc/wins}{0/5}
\pndef{e13d/cifar100-20t/er/shared/adaml21e-3-vs-adamw1e-3/probe/ci}{[$-$11.5, $-$10.2]}
\pndef{e13d/cifar100-20t/er/shared/adaml21e-3-vs-adamw1e-3/probe/diff}{$-$10.8}
\pndef{e13d/cifar100-20t/er/shared/adaml21e-3-vs-adamw1e-3/probe/hw}{0.7}
\pndef{e13d/cifar100-20t/er/shared/adaml21e-3-vs-adamw1e-3/probe/n}{5}
\pndef{e13d/cifar100-20t/er/shared/adaml21e-3-vs-adamw1e-3/probe/p}{$<$0.001}
\pndef{e13d/cifar100-20t/er/shared/adaml21e-3-vs-adamw1e-3/probe/wins}{0/5}
\pndef{e13d/cifar100-20t/er/shared/adaml21e-3-vs-adamw1e-4/acc/ci}{[$-$17.9, $-$15.5]}
\pndef{e13d/cifar100-20t/er/shared/adaml21e-3-vs-adamw1e-4/acc/diff}{$-$16.7}
\pndef{e13d/cifar100-20t/er/shared/adaml21e-3-vs-adamw1e-4/acc/hw}{1.2}
\pndef{e13d/cifar100-20t/er/shared/adaml21e-3-vs-adamw1e-4/acc/n}{5}
\pndef{e13d/cifar100-20t/er/shared/adaml21e-3-vs-adamw1e-4/acc/p}{$<$0.001}
\pndef{e13d/cifar100-20t/er/shared/adaml21e-3-vs-adamw1e-4/acc/wins}{0/5}
\pndef{e13d/cifar100-20t/er/shared/adaml21e-3-vs-adamw1e-4/probe/ci}{[$-$11.4, $-$10.8]}
\pndef{e13d/cifar100-20t/er/shared/adaml21e-3-vs-adamw1e-4/probe/diff}{$-$11.1}
\pndef{e13d/cifar100-20t/er/shared/adaml21e-3-vs-adamw1e-4/probe/hw}{0.3}
\pndef{e13d/cifar100-20t/er/shared/adaml21e-3-vs-adamw1e-4/probe/n}{5}
\pndef{e13d/cifar100-20t/er/shared/adaml21e-3-vs-adamw1e-4/probe/p}{$<$0.001}
\pndef{e13d/cifar100-20t/er/shared/adaml21e-3-vs-adamw1e-4/probe/wins}{0/5}
\pndef{e13d/cifar100-20t/er/shared/adaml21e-3-vs-sgd1e-4/acc/ci}{[$-$19.0, $-$16.8]}
\pndef{e13d/cifar100-20t/er/shared/adaml21e-3-vs-sgd1e-4/acc/diff}{$-$17.9}
\pndef{e13d/cifar100-20t/er/shared/adaml21e-3-vs-sgd1e-4/acc/hw}{1.1}
\pndef{e13d/cifar100-20t/er/shared/adaml21e-3-vs-sgd1e-4/acc/n}{5}
\pndef{e13d/cifar100-20t/er/shared/adaml21e-3-vs-sgd1e-4/acc/p}{$<$0.001}
\pndef{e13d/cifar100-20t/er/shared/adaml21e-3-vs-sgd1e-4/acc/wins}{0/5}
\pndef{e13d/cifar100-20t/er/shared/adaml21e-3-vs-sgd1e-4/probe/ci}{[$-$11.0, $-$10.0]}
\pndef{e13d/cifar100-20t/er/shared/adaml21e-3-vs-sgd1e-4/probe/diff}{$-$10.5}
\pndef{e13d/cifar100-20t/er/shared/adaml21e-3-vs-sgd1e-4/probe/hw}{0.5}
\pndef{e13d/cifar100-20t/er/shared/adaml21e-3-vs-sgd1e-4/probe/n}{5}
\pndef{e13d/cifar100-20t/er/shared/adaml21e-3-vs-sgd1e-4/probe/p}{$<$0.001}
\pndef{e13d/cifar100-20t/er/shared/adaml21e-3-vs-sgd1e-4/probe/wins}{0/5}
\pndef{e13d/cifar100-20t/er/shared/adaml21e-4-vs-adam0/acc/ci}{[$-$4.6, $-$3.5]}
\pndef{e13d/cifar100-20t/er/shared/adaml21e-4-vs-adam0/acc/diff}{$-$4.0}
\pndef{e13d/cifar100-20t/er/shared/adaml21e-4-vs-adam0/acc/hw}{0.5}
\pndef{e13d/cifar100-20t/er/shared/adaml21e-4-vs-adam0/acc/n}{10}
\pndef{e13d/cifar100-20t/er/shared/adaml21e-4-vs-adam0/acc/p}{$<$0.001}
\pndef{e13d/cifar100-20t/er/shared/adaml21e-4-vs-adam0/acc/wins}{0/10}
\pndef{e13d/cifar100-20t/er/shared/adaml21e-4-vs-adam0/probe/ci}{[$-$2.7, $-$1.8]}
\pndef{e13d/cifar100-20t/er/shared/adaml21e-4-vs-adam0/probe/diff}{$-$2.3}
\pndef{e13d/cifar100-20t/er/shared/adaml21e-4-vs-adam0/probe/hw}{0.4}
\pndef{e13d/cifar100-20t/er/shared/adaml21e-4-vs-adam0/probe/n}{10}
\pndef{e13d/cifar100-20t/er/shared/adaml21e-4-vs-adam0/probe/p}{$<$0.001}
\pndef{e13d/cifar100-20t/er/shared/adaml21e-4-vs-adam0/probe/wins}{0/10}
\pndef{e13d/cifar100-20t/er/shared/adaml21e-4-vs-adaml21e-3/acc/ci}{[$+$10.5, $+$14.4]}
\pndef{e13d/cifar100-20t/er/shared/adaml21e-4-vs-adaml21e-3/acc/diff}{$+$12.5}
\pndef{e13d/cifar100-20t/er/shared/adaml21e-4-vs-adaml21e-3/acc/hw}{2.0}
\pndef{e13d/cifar100-20t/er/shared/adaml21e-4-vs-adaml21e-3/acc/n}{5}
\pndef{e13d/cifar100-20t/er/shared/adaml21e-4-vs-adaml21e-3/acc/p}{$<$0.001}
\pndef{e13d/cifar100-20t/er/shared/adaml21e-4-vs-adaml21e-3/acc/wins}{5/5}
\pndef{e13d/cifar100-20t/er/shared/adaml21e-4-vs-adaml21e-3/probe/ci}{[$+$7.9, $+$9.1]}
\pndef{e13d/cifar100-20t/er/shared/adaml21e-4-vs-adaml21e-3/probe/diff}{$+$8.5}
\pndef{e13d/cifar100-20t/er/shared/adaml21e-4-vs-adaml21e-3/probe/hw}{0.6}
\pndef{e13d/cifar100-20t/er/shared/adaml21e-4-vs-adaml21e-3/probe/n}{5}
\pndef{e13d/cifar100-20t/er/shared/adaml21e-4-vs-adaml21e-3/probe/p}{$<$0.001}
\pndef{e13d/cifar100-20t/er/shared/adaml21e-4-vs-adaml21e-3/probe/wins}{5/5}
\pndef{e13d/cifar100-20t/er/shared/adaml21e-4-vs-adaml21e-5/acc/ci}{[$-$3.4, $-$1.7]}
\pndef{e13d/cifar100-20t/er/shared/adaml21e-4-vs-adaml21e-5/acc/diff}{$-$2.5}
\pndef{e13d/cifar100-20t/er/shared/adaml21e-4-vs-adaml21e-5/acc/hw}{0.8}
\pndef{e13d/cifar100-20t/er/shared/adaml21e-4-vs-adaml21e-5/acc/n}{5}
\pndef{e13d/cifar100-20t/er/shared/adaml21e-4-vs-adaml21e-5/acc/p}{0.001}
\pndef{e13d/cifar100-20t/er/shared/adaml21e-4-vs-adaml21e-5/acc/wins}{0/5}
\pndef{e13d/cifar100-20t/er/shared/adaml21e-4-vs-adaml21e-5/probe/ci}{[$-$2.2, $-$0.9]}
\pndef{e13d/cifar100-20t/er/shared/adaml21e-4-vs-adaml21e-5/probe/diff}{$-$1.6}
\pndef{e13d/cifar100-20t/er/shared/adaml21e-4-vs-adaml21e-5/probe/hw}{0.6}
\pndef{e13d/cifar100-20t/er/shared/adaml21e-4-vs-adaml21e-5/probe/n}{5}
\pndef{e13d/cifar100-20t/er/shared/adaml21e-4-vs-adaml21e-5/probe/p}{0.002}
\pndef{e13d/cifar100-20t/er/shared/adaml21e-4-vs-adaml21e-5/probe/wins}{0/5}
\pndef{e13d/cifar100-20t/er/shared/adaml21e-4-vs-adaml23e-5/acc/ci}{[$-$2.6, $-$0.9]}
\pndef{e13d/cifar100-20t/er/shared/adaml21e-4-vs-adaml23e-5/acc/diff}{$-$1.8}
\pndef{e13d/cifar100-20t/er/shared/adaml21e-4-vs-adaml23e-5/acc/hw}{0.8}
\pndef{e13d/cifar100-20t/er/shared/adaml21e-4-vs-adaml23e-5/acc/n}{5}
\pndef{e13d/cifar100-20t/er/shared/adaml21e-4-vs-adaml23e-5/acc/p}{0.004}
\pndef{e13d/cifar100-20t/er/shared/adaml21e-4-vs-adaml23e-5/acc/wins}{0/5}
\pndef{e13d/cifar100-20t/er/shared/adaml21e-4-vs-adaml23e-5/probe/ci}{[$-$1.7, $-$0.5]}
\pndef{e13d/cifar100-20t/er/shared/adaml21e-4-vs-adaml23e-5/probe/diff}{$-$1.1}
\pndef{e13d/cifar100-20t/er/shared/adaml21e-4-vs-adaml23e-5/probe/hw}{0.6}
\pndef{e13d/cifar100-20t/er/shared/adaml21e-4-vs-adaml23e-5/probe/n}{5}
\pndef{e13d/cifar100-20t/er/shared/adaml21e-4-vs-adaml23e-5/probe/p}{0.006}
\pndef{e13d/cifar100-20t/er/shared/adaml21e-4-vs-adaml23e-5/probe/wins}{0/5}
\pndef{e13d/cifar100-20t/er/shared/adaml21e-4-vs-adaml25e-4/acc/ci}{[$+$5.4, $+$8.9]}
\pndef{e13d/cifar100-20t/er/shared/adaml21e-4-vs-adaml25e-4/acc/diff}{$+$7.2}
\pndef{e13d/cifar100-20t/er/shared/adaml21e-4-vs-adaml25e-4/acc/hw}{1.7}
\pndef{e13d/cifar100-20t/er/shared/adaml21e-4-vs-adaml25e-4/acc/n}{5}
\pndef{e13d/cifar100-20t/er/shared/adaml21e-4-vs-adaml25e-4/acc/p}{$<$0.001}
\pndef{e13d/cifar100-20t/er/shared/adaml21e-4-vs-adaml25e-4/acc/wins}{5/5}
\pndef{e13d/cifar100-20t/er/shared/adaml21e-4-vs-adaml25e-4/probe/ci}{[$+$3.6, $+$5.3]}
\pndef{e13d/cifar100-20t/er/shared/adaml21e-4-vs-adaml25e-4/probe/diff}{$+$4.5}
\pndef{e13d/cifar100-20t/er/shared/adaml21e-4-vs-adaml25e-4/probe/hw}{0.9}
\pndef{e13d/cifar100-20t/er/shared/adaml21e-4-vs-adaml25e-4/probe/n}{5}
\pndef{e13d/cifar100-20t/er/shared/adaml21e-4-vs-adaml25e-4/probe/p}{$<$0.001}
\pndef{e13d/cifar100-20t/er/shared/adaml21e-4-vs-adaml25e-4/probe/wins}{5/5}
\pndef{e13d/cifar100-20t/er/shared/adaml21e-4-vs-adaml2masked5e-4/acc/ci}{[$+$1.6, $+$3.2]}
\pndef{e13d/cifar100-20t/er/shared/adaml21e-4-vs-adaml2masked5e-4/acc/diff}{$+$2.4}
\pndef{e13d/cifar100-20t/er/shared/adaml21e-4-vs-adaml2masked5e-4/acc/hw}{0.8}
\pndef{e13d/cifar100-20t/er/shared/adaml21e-4-vs-adaml2masked5e-4/acc/n}{5}
\pndef{e13d/cifar100-20t/er/shared/adaml21e-4-vs-adaml2masked5e-4/acc/p}{0.001}
\pndef{e13d/cifar100-20t/er/shared/adaml21e-4-vs-adaml2masked5e-4/acc/wins}{5/5}
\pndef{e13d/cifar100-20t/er/shared/adaml21e-4-vs-adaml2masked5e-4/probe/ci}{[$+$0.4, $+$1.8]}
\pndef{e13d/cifar100-20t/er/shared/adaml21e-4-vs-adaml2masked5e-4/probe/diff}{$+$1.1}
\pndef{e13d/cifar100-20t/er/shared/adaml21e-4-vs-adaml2masked5e-4/probe/hw}{0.7}
\pndef{e13d/cifar100-20t/er/shared/adaml21e-4-vs-adaml2masked5e-4/probe/n}{5}
\pndef{e13d/cifar100-20t/er/shared/adaml21e-4-vs-adaml2masked5e-4/probe/p}{0.012}
\pndef{e13d/cifar100-20t/er/shared/adaml21e-4-vs-adaml2masked5e-4/probe/wins}{5/5}
\pndef{e13d/cifar100-20t/er/shared/adaml21e-4-vs-adamw0.05/acc/ci}{[$-$4.7, $-$3.7]}
\pndef{e13d/cifar100-20t/er/shared/adaml21e-4-vs-adamw0.05/acc/diff}{$-$4.2}
\pndef{e13d/cifar100-20t/er/shared/adaml21e-4-vs-adamw0.05/acc/hw}{0.5}
\pndef{e13d/cifar100-20t/er/shared/adaml21e-4-vs-adamw0.05/acc/n}{10}
\pndef{e13d/cifar100-20t/er/shared/adaml21e-4-vs-adamw0.05/acc/p}{$<$0.001}
\pndef{e13d/cifar100-20t/er/shared/adaml21e-4-vs-adamw0.05/acc/wins}{0/10}
\pndef{e13d/cifar100-20t/er/shared/adaml21e-4-vs-adamw0.05/probe/ci}{[$-$2.8, $-$1.9]}
\pndef{e13d/cifar100-20t/er/shared/adaml21e-4-vs-adamw0.05/probe/diff}{$-$2.4}
\pndef{e13d/cifar100-20t/er/shared/adaml21e-4-vs-adamw0.05/probe/hw}{0.4}
\pndef{e13d/cifar100-20t/er/shared/adaml21e-4-vs-adamw0.05/probe/n}{10}
\pndef{e13d/cifar100-20t/er/shared/adaml21e-4-vs-adamw0.05/probe/p}{$<$0.001}
\pndef{e13d/cifar100-20t/er/shared/adaml21e-4-vs-adamw0.05/probe/wins}{0/10}
\pndef{e13d/cifar100-20t/er/shared/adaml21e-4-vs-adamw0.1/acc/ci}{[$-$5.0, $-$3.7]}
\pndef{e13d/cifar100-20t/er/shared/adaml21e-4-vs-adamw0.1/acc/diff}{$-$4.3}
\pndef{e13d/cifar100-20t/er/shared/adaml21e-4-vs-adamw0.1/acc/hw}{0.7}
\pndef{e13d/cifar100-20t/er/shared/adaml21e-4-vs-adamw0.1/acc/n}{5}
\pndef{e13d/cifar100-20t/er/shared/adaml21e-4-vs-adamw0.1/acc/p}{$<$0.001}
\pndef{e13d/cifar100-20t/er/shared/adaml21e-4-vs-adamw0.1/acc/wins}{0/5}
\pndef{e13d/cifar100-20t/er/shared/adaml21e-4-vs-adamw0.1/probe/ci}{[$-$3.3, $-$2.0]}
\pndef{e13d/cifar100-20t/er/shared/adaml21e-4-vs-adamw0.1/probe/diff}{$-$2.7}
\pndef{e13d/cifar100-20t/er/shared/adaml21e-4-vs-adamw0.1/probe/hw}{0.6}
\pndef{e13d/cifar100-20t/er/shared/adaml21e-4-vs-adamw0.1/probe/n}{5}
\pndef{e13d/cifar100-20t/er/shared/adaml21e-4-vs-adamw0.1/probe/p}{$<$0.001}
\pndef{e13d/cifar100-20t/er/shared/adaml21e-4-vs-adamw0.1/probe/wins}{0/5}
\pndef{e13d/cifar100-20t/er/shared/adaml21e-4-vs-adamw1e-2/acc/ci}{[$-$5.4, $-$2.3]}
\pndef{e13d/cifar100-20t/er/shared/adaml21e-4-vs-adamw1e-2/acc/diff}{$-$3.9}
\pndef{e13d/cifar100-20t/er/shared/adaml21e-4-vs-adamw1e-2/acc/hw}{1.5}
\pndef{e13d/cifar100-20t/er/shared/adaml21e-4-vs-adamw1e-2/acc/n}{5}
\pndef{e13d/cifar100-20t/er/shared/adaml21e-4-vs-adamw1e-2/acc/p}{0.002}
\pndef{e13d/cifar100-20t/er/shared/adaml21e-4-vs-adamw1e-2/acc/wins}{0/5}
\pndef{e13d/cifar100-20t/er/shared/adaml21e-4-vs-adamw1e-2/probe/ci}{[$-$3.0, $-$1.6]}
\pndef{e13d/cifar100-20t/er/shared/adaml21e-4-vs-adamw1e-2/probe/diff}{$-$2.3}
\pndef{e13d/cifar100-20t/er/shared/adaml21e-4-vs-adamw1e-2/probe/hw}{0.7}
\pndef{e13d/cifar100-20t/er/shared/adaml21e-4-vs-adamw1e-2/probe/n}{5}
\pndef{e13d/cifar100-20t/er/shared/adaml21e-4-vs-adamw1e-2/probe/p}{$<$0.001}
\pndef{e13d/cifar100-20t/er/shared/adaml21e-4-vs-adamw1e-2/probe/wins}{0/5}
\pndef{e13d/cifar100-20t/er/shared/adaml21e-4-vs-adamw1e-3/acc/ci}{[$-$5.5, $-$2.9]}
\pndef{e13d/cifar100-20t/er/shared/adaml21e-4-vs-adamw1e-3/acc/diff}{$-$4.2}
\pndef{e13d/cifar100-20t/er/shared/adaml21e-4-vs-adamw1e-3/acc/hw}{1.3}
\pndef{e13d/cifar100-20t/er/shared/adaml21e-4-vs-adamw1e-3/acc/n}{5}
\pndef{e13d/cifar100-20t/er/shared/adaml21e-4-vs-adamw1e-3/acc/p}{$<$0.001}
\pndef{e13d/cifar100-20t/er/shared/adaml21e-4-vs-adamw1e-3/acc/wins}{0/5}
\pndef{e13d/cifar100-20t/er/shared/adaml21e-4-vs-adamw1e-3/probe/ci}{[$-$2.8, $-$1.8]}
\pndef{e13d/cifar100-20t/er/shared/adaml21e-4-vs-adamw1e-3/probe/diff}{$-$2.3}
\pndef{e13d/cifar100-20t/er/shared/adaml21e-4-vs-adamw1e-3/probe/hw}{0.5}
\pndef{e13d/cifar100-20t/er/shared/adaml21e-4-vs-adamw1e-3/probe/n}{5}
\pndef{e13d/cifar100-20t/er/shared/adaml21e-4-vs-adamw1e-3/probe/p}{$<$0.001}
\pndef{e13d/cifar100-20t/er/shared/adaml21e-4-vs-adamw1e-3/probe/wins}{0/5}
\pndef{e13d/cifar100-20t/er/shared/adaml21e-4-vs-adamw1e-4/acc/ci}{[$-$5.4, $-$3.1]}
\pndef{e13d/cifar100-20t/er/shared/adaml21e-4-vs-adamw1e-4/acc/diff}{$-$4.2}
\pndef{e13d/cifar100-20t/er/shared/adaml21e-4-vs-adamw1e-4/acc/hw}{1.2}
\pndef{e13d/cifar100-20t/er/shared/adaml21e-4-vs-adamw1e-4/acc/n}{5}
\pndef{e13d/cifar100-20t/er/shared/adaml21e-4-vs-adamw1e-4/acc/p}{$<$0.001}
\pndef{e13d/cifar100-20t/er/shared/adaml21e-4-vs-adamw1e-4/acc/wins}{0/5}
\pndef{e13d/cifar100-20t/er/shared/adaml21e-4-vs-adamw1e-4/probe/ci}{[$-$3.1, $-$2.1]}
\pndef{e13d/cifar100-20t/er/shared/adaml21e-4-vs-adamw1e-4/probe/diff}{$-$2.6}
\pndef{e13d/cifar100-20t/er/shared/adaml21e-4-vs-adamw1e-4/probe/hw}{0.5}
\pndef{e13d/cifar100-20t/er/shared/adaml21e-4-vs-adamw1e-4/probe/n}{5}
\pndef{e13d/cifar100-20t/er/shared/adaml21e-4-vs-adamw1e-4/probe/p}{$<$0.001}
\pndef{e13d/cifar100-20t/er/shared/adaml21e-4-vs-adamw1e-4/probe/wins}{0/5}
\pndef{e13d/cifar100-20t/er/shared/adaml21e-4-vs-sgd1e-4/acc/ci}{[$-$7.5, $-$3.3]}
\pndef{e13d/cifar100-20t/er/shared/adaml21e-4-vs-sgd1e-4/acc/diff}{$-$5.4}
\pndef{e13d/cifar100-20t/er/shared/adaml21e-4-vs-sgd1e-4/acc/hw}{2.1}
\pndef{e13d/cifar100-20t/er/shared/adaml21e-4-vs-sgd1e-4/acc/n}{5}
\pndef{e13d/cifar100-20t/er/shared/adaml21e-4-vs-sgd1e-4/acc/p}{0.002}
\pndef{e13d/cifar100-20t/er/shared/adaml21e-4-vs-sgd1e-4/acc/wins}{0/5}
\pndef{e13d/cifar100-20t/er/shared/adaml21e-4-vs-sgd1e-4/probe/ci}{[$-$3.1, $-$0.9]}
\pndef{e13d/cifar100-20t/er/shared/adaml21e-4-vs-sgd1e-4/probe/diff}{$-$2.0}
\pndef{e13d/cifar100-20t/er/shared/adaml21e-4-vs-sgd1e-4/probe/hw}{1.1}
\pndef{e13d/cifar100-20t/er/shared/adaml21e-4-vs-sgd1e-4/probe/n}{5}
\pndef{e13d/cifar100-20t/er/shared/adaml21e-4-vs-sgd1e-4/probe/p}{0.007}
\pndef{e13d/cifar100-20t/er/shared/adaml21e-4-vs-sgd1e-4/probe/wins}{0/5}
\pndef{e13d/cifar100-20t/er/shared/adaml21e-5-vs-adam0/acc/ci}{[$-$2.3, $-$1.0]}
\pndef{e13d/cifar100-20t/er/shared/adaml21e-5-vs-adam0/acc/diff}{$-$1.6}
\pndef{e13d/cifar100-20t/er/shared/adaml21e-5-vs-adam0/acc/hw}{0.6}
\pndef{e13d/cifar100-20t/er/shared/adaml21e-5-vs-adam0/acc/n}{5}
\pndef{e13d/cifar100-20t/er/shared/adaml21e-5-vs-adam0/acc/p}{0.002}
\pndef{e13d/cifar100-20t/er/shared/adaml21e-5-vs-adam0/acc/wins}{0/5}
\pndef{e13d/cifar100-20t/er/shared/adaml21e-5-vs-adam0/probe/ci}{[$-$1.8, $-$0.1]}
\pndef{e13d/cifar100-20t/er/shared/adaml21e-5-vs-adam0/probe/diff}{$-$0.9}
\pndef{e13d/cifar100-20t/er/shared/adaml21e-5-vs-adam0/probe/hw}{0.9}
\pndef{e13d/cifar100-20t/er/shared/adaml21e-5-vs-adam0/probe/n}{5}
\pndef{e13d/cifar100-20t/er/shared/adaml21e-5-vs-adam0/probe/p}{0.042}
\pndef{e13d/cifar100-20t/er/shared/adaml21e-5-vs-adam0/probe/wins}{0/5}
\pndef{e13d/cifar100-20t/er/shared/adaml21e-5-vs-adaml21e-3/acc/ci}{[$+$13.6, $+$16.4]}
\pndef{e13d/cifar100-20t/er/shared/adaml21e-5-vs-adaml21e-3/acc/diff}{$+$15.0}
\pndef{e13d/cifar100-20t/er/shared/adaml21e-5-vs-adaml21e-3/acc/hw}{1.4}
\pndef{e13d/cifar100-20t/er/shared/adaml21e-5-vs-adaml21e-3/acc/n}{5}
\pndef{e13d/cifar100-20t/er/shared/adaml21e-5-vs-adaml21e-3/acc/p}{$<$0.001}
\pndef{e13d/cifar100-20t/er/shared/adaml21e-5-vs-adaml21e-3/acc/wins}{5/5}
\pndef{e13d/cifar100-20t/er/shared/adaml21e-5-vs-adaml21e-3/probe/ci}{[$+$9.6, $+$10.6]}
\pndef{e13d/cifar100-20t/er/shared/adaml21e-5-vs-adaml21e-3/probe/diff}{$+$10.1}
\pndef{e13d/cifar100-20t/er/shared/adaml21e-5-vs-adaml21e-3/probe/hw}{0.5}
\pndef{e13d/cifar100-20t/er/shared/adaml21e-5-vs-adaml21e-3/probe/n}{5}
\pndef{e13d/cifar100-20t/er/shared/adaml21e-5-vs-adaml21e-3/probe/p}{$<$0.001}
\pndef{e13d/cifar100-20t/er/shared/adaml21e-5-vs-adaml21e-3/probe/wins}{5/5}
\pndef{e13d/cifar100-20t/er/shared/adaml21e-5-vs-adaml21e-4/acc/ci}{[$+$1.7, $+$3.4]}
\pndef{e13d/cifar100-20t/er/shared/adaml21e-5-vs-adaml21e-4/acc/diff}{$+$2.5}
\pndef{e13d/cifar100-20t/er/shared/adaml21e-5-vs-adaml21e-4/acc/hw}{0.8}
\pndef{e13d/cifar100-20t/er/shared/adaml21e-5-vs-adaml21e-4/acc/n}{5}
\pndef{e13d/cifar100-20t/er/shared/adaml21e-5-vs-adaml21e-4/acc/p}{0.001}
\pndef{e13d/cifar100-20t/er/shared/adaml21e-5-vs-adaml21e-4/acc/wins}{5/5}
\pndef{e13d/cifar100-20t/er/shared/adaml21e-5-vs-adaml21e-4/probe/ci}{[$+$0.9, $+$2.2]}
\pndef{e13d/cifar100-20t/er/shared/adaml21e-5-vs-adaml21e-4/probe/diff}{$+$1.6}
\pndef{e13d/cifar100-20t/er/shared/adaml21e-5-vs-adaml21e-4/probe/hw}{0.6}
\pndef{e13d/cifar100-20t/er/shared/adaml21e-5-vs-adaml21e-4/probe/n}{5}
\pndef{e13d/cifar100-20t/er/shared/adaml21e-5-vs-adaml21e-4/probe/p}{0.002}
\pndef{e13d/cifar100-20t/er/shared/adaml21e-5-vs-adaml21e-4/probe/wins}{5/5}
\pndef{e13d/cifar100-20t/er/shared/adaml21e-5-vs-adaml23e-5/acc/ci}{[$+$0.5, $+$1.0]}
\pndef{e13d/cifar100-20t/er/shared/adaml21e-5-vs-adaml23e-5/acc/diff}{$+$0.8}
\pndef{e13d/cifar100-20t/er/shared/adaml21e-5-vs-adaml23e-5/acc/hw}{0.3}
\pndef{e13d/cifar100-20t/er/shared/adaml21e-5-vs-adaml23e-5/acc/n}{5}
\pndef{e13d/cifar100-20t/er/shared/adaml21e-5-vs-adaml23e-5/acc/p}{0.002}
\pndef{e13d/cifar100-20t/er/shared/adaml21e-5-vs-adaml23e-5/acc/wins}{5/5}
\pndef{e13d/cifar100-20t/er/shared/adaml21e-5-vs-adaml23e-5/probe/ci}{[$-$0.2, $+$1.1]}
\pndef{e13d/cifar100-20t/er/shared/adaml21e-5-vs-adaml23e-5/probe/diff}{$+$0.5}
\pndef{e13d/cifar100-20t/er/shared/adaml21e-5-vs-adaml23e-5/probe/hw}{0.7}
\pndef{e13d/cifar100-20t/er/shared/adaml21e-5-vs-adaml23e-5/probe/n}{5}
\pndef{e13d/cifar100-20t/er/shared/adaml21e-5-vs-adaml23e-5/probe/p}{0.114}
\pndef{e13d/cifar100-20t/er/shared/adaml21e-5-vs-adaml23e-5/probe/wins}{3/5}
\pndef{e13d/cifar100-20t/er/shared/adaml21e-5-vs-adaml25e-4/acc/ci}{[$+$8.5, $+$10.9]}
\pndef{e13d/cifar100-20t/er/shared/adaml21e-5-vs-adaml25e-4/acc/diff}{$+$9.7}
\pndef{e13d/cifar100-20t/er/shared/adaml21e-5-vs-adaml25e-4/acc/hw}{1.2}
\pndef{e13d/cifar100-20t/er/shared/adaml21e-5-vs-adaml25e-4/acc/n}{5}
\pndef{e13d/cifar100-20t/er/shared/adaml21e-5-vs-adaml25e-4/acc/p}{$<$0.001}
\pndef{e13d/cifar100-20t/er/shared/adaml21e-5-vs-adaml25e-4/acc/wins}{5/5}
\pndef{e13d/cifar100-20t/er/shared/adaml21e-5-vs-adaml25e-4/probe/ci}{[$+$4.7, $+$7.3]}
\pndef{e13d/cifar100-20t/er/shared/adaml21e-5-vs-adaml25e-4/probe/diff}{$+$6.0}
\pndef{e13d/cifar100-20t/er/shared/adaml21e-5-vs-adaml25e-4/probe/hw}{1.3}
\pndef{e13d/cifar100-20t/er/shared/adaml21e-5-vs-adaml25e-4/probe/n}{5}
\pndef{e13d/cifar100-20t/er/shared/adaml21e-5-vs-adaml25e-4/probe/p}{$<$0.001}
\pndef{e13d/cifar100-20t/er/shared/adaml21e-5-vs-adaml25e-4/probe/wins}{5/5}
\pndef{e13d/cifar100-20t/er/shared/adaml21e-5-vs-adaml2masked5e-4/acc/ci}{[$+$4.1, $+$5.7]}
\pndef{e13d/cifar100-20t/er/shared/adaml21e-5-vs-adaml2masked5e-4/acc/diff}{$+$4.9}
\pndef{e13d/cifar100-20t/er/shared/adaml21e-5-vs-adaml2masked5e-4/acc/hw}{0.8}
\pndef{e13d/cifar100-20t/er/shared/adaml21e-5-vs-adaml2masked5e-4/acc/n}{5}
\pndef{e13d/cifar100-20t/er/shared/adaml21e-5-vs-adaml2masked5e-4/acc/p}{$<$0.001}
\pndef{e13d/cifar100-20t/er/shared/adaml21e-5-vs-adaml2masked5e-4/acc/wins}{5/5}
\pndef{e13d/cifar100-20t/er/shared/adaml21e-5-vs-adaml2masked5e-4/probe/ci}{[$+$1.6, $+$3.7]}
\pndef{e13d/cifar100-20t/er/shared/adaml21e-5-vs-adaml2masked5e-4/probe/diff}{$+$2.6}
\pndef{e13d/cifar100-20t/er/shared/adaml21e-5-vs-adaml2masked5e-4/probe/hw}{1.1}
\pndef{e13d/cifar100-20t/er/shared/adaml21e-5-vs-adaml2masked5e-4/probe/n}{5}
\pndef{e13d/cifar100-20t/er/shared/adaml21e-5-vs-adaml2masked5e-4/probe/p}{0.002}
\pndef{e13d/cifar100-20t/er/shared/adaml21e-5-vs-adaml2masked5e-4/probe/wins}{5/5}
\pndef{e13d/cifar100-20t/er/shared/adaml21e-5-vs-adamw0.05/acc/ci}{[$-$2.5, $-$1.3]}
\pndef{e13d/cifar100-20t/er/shared/adaml21e-5-vs-adamw0.05/acc/diff}{$-$1.9}
\pndef{e13d/cifar100-20t/er/shared/adaml21e-5-vs-adamw0.05/acc/hw}{0.6}
\pndef{e13d/cifar100-20t/er/shared/adaml21e-5-vs-adamw0.05/acc/n}{5}
\pndef{e13d/cifar100-20t/er/shared/adaml21e-5-vs-adamw0.05/acc/p}{$<$0.001}
\pndef{e13d/cifar100-20t/er/shared/adaml21e-5-vs-adamw0.05/acc/wins}{0/5}
\pndef{e13d/cifar100-20t/er/shared/adaml21e-5-vs-adamw0.05/probe/ci}{[$-$2.0, $-$0.4]}
\pndef{e13d/cifar100-20t/er/shared/adaml21e-5-vs-adamw0.05/probe/diff}{$-$1.2}
\pndef{e13d/cifar100-20t/er/shared/adaml21e-5-vs-adamw0.05/probe/hw}{0.8}
\pndef{e13d/cifar100-20t/er/shared/adaml21e-5-vs-adamw0.05/probe/n}{5}
\pndef{e13d/cifar100-20t/er/shared/adaml21e-5-vs-adamw0.05/probe/p}{0.016}
\pndef{e13d/cifar100-20t/er/shared/adaml21e-5-vs-adamw0.05/probe/wins}{0/5}
\pndef{e13d/cifar100-20t/er/shared/adaml21e-5-vs-adamw0.1/acc/ci}{[$-$2.0, $-$1.6]}
\pndef{e13d/cifar100-20t/er/shared/adaml21e-5-vs-adamw0.1/acc/diff}{$-$1.8}
\pndef{e13d/cifar100-20t/er/shared/adaml21e-5-vs-adamw0.1/acc/hw}{0.2}
\pndef{e13d/cifar100-20t/er/shared/adaml21e-5-vs-adamw0.1/acc/n}{5}
\pndef{e13d/cifar100-20t/er/shared/adaml21e-5-vs-adamw0.1/acc/p}{$<$0.001}
\pndef{e13d/cifar100-20t/er/shared/adaml21e-5-vs-adamw0.1/acc/wins}{0/5}
\pndef{e13d/cifar100-20t/er/shared/adaml21e-5-vs-adamw0.1/probe/ci}{[$-$1.9, $-$0.3]}
\pndef{e13d/cifar100-20t/er/shared/adaml21e-5-vs-adamw0.1/probe/diff}{$-$1.1}
\pndef{e13d/cifar100-20t/er/shared/adaml21e-5-vs-adamw0.1/probe/hw}{0.8}
\pndef{e13d/cifar100-20t/er/shared/adaml21e-5-vs-adamw0.1/probe/n}{5}
\pndef{e13d/cifar100-20t/er/shared/adaml21e-5-vs-adamw0.1/probe/p}{0.017}
\pndef{e13d/cifar100-20t/er/shared/adaml21e-5-vs-adamw0.1/probe/wins}{0/5}
\pndef{e13d/cifar100-20t/er/shared/adaml21e-5-vs-adamw1e-2/acc/ci}{[$-$2.2, $-$0.4]}
\pndef{e13d/cifar100-20t/er/shared/adaml21e-5-vs-adamw1e-2/acc/diff}{$-$1.3}
\pndef{e13d/cifar100-20t/er/shared/adaml21e-5-vs-adamw1e-2/acc/hw}{0.9}
\pndef{e13d/cifar100-20t/er/shared/adaml21e-5-vs-adamw1e-2/acc/n}{5}
\pndef{e13d/cifar100-20t/er/shared/adaml21e-5-vs-adamw1e-2/acc/p}{0.014}
\pndef{e13d/cifar100-20t/er/shared/adaml21e-5-vs-adamw1e-2/acc/wins}{0/5}
\pndef{e13d/cifar100-20t/er/shared/adaml21e-5-vs-adamw1e-2/probe/ci}{[$-$1.3, $-$0.2]}
\pndef{e13d/cifar100-20t/er/shared/adaml21e-5-vs-adamw1e-2/probe/diff}{$-$0.7}
\pndef{e13d/cifar100-20t/er/shared/adaml21e-5-vs-adamw1e-2/probe/hw}{0.6}
\pndef{e13d/cifar100-20t/er/shared/adaml21e-5-vs-adamw1e-2/probe/n}{5}
\pndef{e13d/cifar100-20t/er/shared/adaml21e-5-vs-adamw1e-2/probe/p}{0.024}
\pndef{e13d/cifar100-20t/er/shared/adaml21e-5-vs-adamw1e-2/probe/wins}{0/5}
\pndef{e13d/cifar100-20t/er/shared/adaml21e-5-vs-adamw1e-3/acc/ci}{[$-$2.6, $-$0.7]}
\pndef{e13d/cifar100-20t/er/shared/adaml21e-5-vs-adamw1e-3/acc/diff}{$-$1.7}
\pndef{e13d/cifar100-20t/er/shared/adaml21e-5-vs-adamw1e-3/acc/hw}{1.0}
\pndef{e13d/cifar100-20t/er/shared/adaml21e-5-vs-adamw1e-3/acc/n}{5}
\pndef{e13d/cifar100-20t/er/shared/adaml21e-5-vs-adamw1e-3/acc/p}{0.009}
\pndef{e13d/cifar100-20t/er/shared/adaml21e-5-vs-adamw1e-3/acc/wins}{0/5}
\pndef{e13d/cifar100-20t/er/shared/adaml21e-5-vs-adamw1e-3/probe/ci}{[$-$1.7, $+$0.2]}
\pndef{e13d/cifar100-20t/er/shared/adaml21e-5-vs-adamw1e-3/probe/diff}{$-$0.7}
\pndef{e13d/cifar100-20t/er/shared/adaml21e-5-vs-adamw1e-3/probe/hw}{0.9}
\pndef{e13d/cifar100-20t/er/shared/adaml21e-5-vs-adamw1e-3/probe/n}{5}
\pndef{e13d/cifar100-20t/er/shared/adaml21e-5-vs-adamw1e-3/probe/p}{0.094}
\pndef{e13d/cifar100-20t/er/shared/adaml21e-5-vs-adamw1e-3/probe/wins}{1/5}
\pndef{e13d/cifar100-20t/er/shared/adaml21e-5-vs-adamw1e-4/acc/ci}{[$-$2.5, $-$0.9]}
\pndef{e13d/cifar100-20t/er/shared/adaml21e-5-vs-adamw1e-4/acc/diff}{$-$1.7}
\pndef{e13d/cifar100-20t/er/shared/adaml21e-5-vs-adamw1e-4/acc/hw}{0.8}
\pndef{e13d/cifar100-20t/er/shared/adaml21e-5-vs-adamw1e-4/acc/n}{5}
\pndef{e13d/cifar100-20t/er/shared/adaml21e-5-vs-adamw1e-4/acc/p}{0.005}
\pndef{e13d/cifar100-20t/er/shared/adaml21e-5-vs-adamw1e-4/acc/wins}{0/5}
\pndef{e13d/cifar100-20t/er/shared/adaml21e-5-vs-adamw1e-4/probe/ci}{[$-$1.5, $-$0.5]}
\pndef{e13d/cifar100-20t/er/shared/adaml21e-5-vs-adamw1e-4/probe/diff}{$-$1.0}
\pndef{e13d/cifar100-20t/er/shared/adaml21e-5-vs-adamw1e-4/probe/hw}{0.5}
\pndef{e13d/cifar100-20t/er/shared/adaml21e-5-vs-adamw1e-4/probe/n}{5}
\pndef{e13d/cifar100-20t/er/shared/adaml21e-5-vs-adamw1e-4/probe/p}{0.005}
\pndef{e13d/cifar100-20t/er/shared/adaml21e-5-vs-adamw1e-4/probe/wins}{0/5}
\pndef{e13d/cifar100-20t/er/shared/adaml21e-5-vs-sgd1e-4/acc/ci}{[$-$4.4, $-$1.4]}
\pndef{e13d/cifar100-20t/er/shared/adaml21e-5-vs-sgd1e-4/acc/diff}{$-$2.9}
\pndef{e13d/cifar100-20t/er/shared/adaml21e-5-vs-sgd1e-4/acc/hw}{1.5}
\pndef{e13d/cifar100-20t/er/shared/adaml21e-5-vs-sgd1e-4/acc/n}{5}
\pndef{e13d/cifar100-20t/er/shared/adaml21e-5-vs-sgd1e-4/acc/p}{0.006}
\pndef{e13d/cifar100-20t/er/shared/adaml21e-5-vs-sgd1e-4/acc/wins}{0/5}
\pndef{e13d/cifar100-20t/er/shared/adaml21e-5-vs-sgd1e-4/probe/ci}{[$-$1.3, $+$0.5]}
\pndef{e13d/cifar100-20t/er/shared/adaml21e-5-vs-sgd1e-4/probe/diff}{$-$0.4}
\pndef{e13d/cifar100-20t/er/shared/adaml21e-5-vs-sgd1e-4/probe/hw}{0.9}
\pndef{e13d/cifar100-20t/er/shared/adaml21e-5-vs-sgd1e-4/probe/n}{5}
\pndef{e13d/cifar100-20t/er/shared/adaml21e-5-vs-sgd1e-4/probe/p}{0.258}
\pndef{e13d/cifar100-20t/er/shared/adaml21e-5-vs-sgd1e-4/probe/wins}{2/5}
\pndef{e13d/cifar100-20t/er/shared/adaml23e-5-vs-adam0/acc/ci}{[$-$2.9, $-$1.9]}
\pndef{e13d/cifar100-20t/er/shared/adaml23e-5-vs-adam0/acc/diff}{$-$2.4}
\pndef{e13d/cifar100-20t/er/shared/adaml23e-5-vs-adam0/acc/hw}{0.5}
\pndef{e13d/cifar100-20t/er/shared/adaml23e-5-vs-adam0/acc/n}{5}
\pndef{e13d/cifar100-20t/er/shared/adaml23e-5-vs-adam0/acc/p}{$<$0.001}
\pndef{e13d/cifar100-20t/er/shared/adaml23e-5-vs-adam0/acc/wins}{0/5}
\pndef{e13d/cifar100-20t/er/shared/adaml23e-5-vs-adam0/probe/ci}{[$-$1.8, $-$1.0]}
\pndef{e13d/cifar100-20t/er/shared/adaml23e-5-vs-adam0/probe/diff}{$-$1.4}
\pndef{e13d/cifar100-20t/er/shared/adaml23e-5-vs-adam0/probe/hw}{0.4}
\pndef{e13d/cifar100-20t/er/shared/adaml23e-5-vs-adam0/probe/n}{5}
\pndef{e13d/cifar100-20t/er/shared/adaml23e-5-vs-adam0/probe/p}{$<$0.001}
\pndef{e13d/cifar100-20t/er/shared/adaml23e-5-vs-adam0/probe/wins}{0/5}
\pndef{e13d/cifar100-20t/er/shared/adaml23e-5-vs-adaml21e-3/acc/ci}{[$+$12.8, $+$15.8]}
\pndef{e13d/cifar100-20t/er/shared/adaml23e-5-vs-adaml21e-3/acc/diff}{$+$14.3}
\pndef{e13d/cifar100-20t/er/shared/adaml23e-5-vs-adaml21e-3/acc/hw}{1.5}
\pndef{e13d/cifar100-20t/er/shared/adaml23e-5-vs-adaml21e-3/acc/n}{5}
\pndef{e13d/cifar100-20t/er/shared/adaml23e-5-vs-adaml21e-3/acc/p}{$<$0.001}
\pndef{e13d/cifar100-20t/er/shared/adaml23e-5-vs-adaml21e-3/acc/wins}{5/5}
\pndef{e13d/cifar100-20t/er/shared/adaml23e-5-vs-adaml21e-3/probe/ci}{[$+$8.9, $+$10.3]}
\pndef{e13d/cifar100-20t/er/shared/adaml23e-5-vs-adaml21e-3/probe/diff}{$+$9.6}
\pndef{e13d/cifar100-20t/er/shared/adaml23e-5-vs-adaml21e-3/probe/hw}{0.7}
\pndef{e13d/cifar100-20t/er/shared/adaml23e-5-vs-adaml21e-3/probe/n}{5}
\pndef{e13d/cifar100-20t/er/shared/adaml23e-5-vs-adaml21e-3/probe/p}{$<$0.001}
\pndef{e13d/cifar100-20t/er/shared/adaml23e-5-vs-adaml21e-3/probe/wins}{5/5}
\pndef{e13d/cifar100-20t/er/shared/adaml23e-5-vs-adaml21e-4/acc/ci}{[$+$0.9, $+$2.6]}
\pndef{e13d/cifar100-20t/er/shared/adaml23e-5-vs-adaml21e-4/acc/diff}{$+$1.8}
\pndef{e13d/cifar100-20t/er/shared/adaml23e-5-vs-adaml21e-4/acc/hw}{0.8}
\pndef{e13d/cifar100-20t/er/shared/adaml23e-5-vs-adaml21e-4/acc/n}{5}
\pndef{e13d/cifar100-20t/er/shared/adaml23e-5-vs-adaml21e-4/acc/p}{0.004}
\pndef{e13d/cifar100-20t/er/shared/adaml23e-5-vs-adaml21e-4/acc/wins}{5/5}
\pndef{e13d/cifar100-20t/er/shared/adaml23e-5-vs-adaml21e-4/probe/ci}{[$+$0.5, $+$1.7]}
\pndef{e13d/cifar100-20t/er/shared/adaml23e-5-vs-adaml21e-4/probe/diff}{$+$1.1}
\pndef{e13d/cifar100-20t/er/shared/adaml23e-5-vs-adaml21e-4/probe/hw}{0.6}
\pndef{e13d/cifar100-20t/er/shared/adaml23e-5-vs-adaml21e-4/probe/n}{5}
\pndef{e13d/cifar100-20t/er/shared/adaml23e-5-vs-adaml21e-4/probe/p}{0.006}
\pndef{e13d/cifar100-20t/er/shared/adaml23e-5-vs-adaml21e-4/probe/wins}{5/5}
\pndef{e13d/cifar100-20t/er/shared/adaml23e-5-vs-adaml21e-5/acc/ci}{[$-$1.0, $-$0.5]}
\pndef{e13d/cifar100-20t/er/shared/adaml23e-5-vs-adaml21e-5/acc/diff}{$-$0.8}
\pndef{e13d/cifar100-20t/er/shared/adaml23e-5-vs-adaml21e-5/acc/hw}{0.3}
\pndef{e13d/cifar100-20t/er/shared/adaml23e-5-vs-adaml21e-5/acc/n}{5}
\pndef{e13d/cifar100-20t/er/shared/adaml23e-5-vs-adaml21e-5/acc/p}{0.002}
\pndef{e13d/cifar100-20t/er/shared/adaml23e-5-vs-adaml21e-5/acc/wins}{0/5}
\pndef{e13d/cifar100-20t/er/shared/adaml23e-5-vs-adaml21e-5/probe/ci}{[$-$1.1, $+$0.2]}
\pndef{e13d/cifar100-20t/er/shared/adaml23e-5-vs-adaml21e-5/probe/diff}{$-$0.5}
\pndef{e13d/cifar100-20t/er/shared/adaml23e-5-vs-adaml21e-5/probe/hw}{0.7}
\pndef{e13d/cifar100-20t/er/shared/adaml23e-5-vs-adaml21e-5/probe/n}{5}
\pndef{e13d/cifar100-20t/er/shared/adaml23e-5-vs-adaml21e-5/probe/p}{0.114}
\pndef{e13d/cifar100-20t/er/shared/adaml23e-5-vs-adaml21e-5/probe/wins}{2/5}
\pndef{e13d/cifar100-20t/er/shared/adaml23e-5-vs-adaml25e-4/acc/ci}{[$+$7.9, $+$10.0]}
\pndef{e13d/cifar100-20t/er/shared/adaml23e-5-vs-adaml25e-4/acc/diff}{$+$8.9}
\pndef{e13d/cifar100-20t/er/shared/adaml23e-5-vs-adaml25e-4/acc/hw}{1.0}
\pndef{e13d/cifar100-20t/er/shared/adaml23e-5-vs-adaml25e-4/acc/n}{5}
\pndef{e13d/cifar100-20t/er/shared/adaml23e-5-vs-adaml25e-4/acc/p}{$<$0.001}
\pndef{e13d/cifar100-20t/er/shared/adaml23e-5-vs-adaml25e-4/acc/wins}{5/5}
\pndef{e13d/cifar100-20t/er/shared/adaml23e-5-vs-adaml25e-4/probe/ci}{[$+$4.4, $+$6.7]}
\pndef{e13d/cifar100-20t/er/shared/adaml23e-5-vs-adaml25e-4/probe/diff}{$+$5.5}
\pndef{e13d/cifar100-20t/er/shared/adaml23e-5-vs-adaml25e-4/probe/hw}{1.2}
\pndef{e13d/cifar100-20t/er/shared/adaml23e-5-vs-adaml25e-4/probe/n}{5}
\pndef{e13d/cifar100-20t/er/shared/adaml23e-5-vs-adaml25e-4/probe/p}{$<$0.001}
\pndef{e13d/cifar100-20t/er/shared/adaml23e-5-vs-adaml25e-4/probe/wins}{5/5}
\pndef{e13d/cifar100-20t/er/shared/adaml23e-5-vs-adaml2masked5e-4/acc/ci}{[$+$3.5, $+$4.7]}
\pndef{e13d/cifar100-20t/er/shared/adaml23e-5-vs-adaml2masked5e-4/acc/diff}{$+$4.1}
\pndef{e13d/cifar100-20t/er/shared/adaml23e-5-vs-adaml2masked5e-4/acc/hw}{0.6}
\pndef{e13d/cifar100-20t/er/shared/adaml23e-5-vs-adaml2masked5e-4/acc/n}{5}
\pndef{e13d/cifar100-20t/er/shared/adaml23e-5-vs-adaml2masked5e-4/acc/p}{$<$0.001}
\pndef{e13d/cifar100-20t/er/shared/adaml23e-5-vs-adaml2masked5e-4/acc/wins}{5/5}
\pndef{e13d/cifar100-20t/er/shared/adaml23e-5-vs-adaml2masked5e-4/probe/ci}{[$+$1.0, $+$3.3]}
\pndef{e13d/cifar100-20t/er/shared/adaml23e-5-vs-adaml2masked5e-4/probe/diff}{$+$2.1}
\pndef{e13d/cifar100-20t/er/shared/adaml23e-5-vs-adaml2masked5e-4/probe/hw}{1.2}
\pndef{e13d/cifar100-20t/er/shared/adaml23e-5-vs-adaml2masked5e-4/probe/n}{5}
\pndef{e13d/cifar100-20t/er/shared/adaml23e-5-vs-adaml2masked5e-4/probe/p}{0.007}
\pndef{e13d/cifar100-20t/er/shared/adaml23e-5-vs-adaml2masked5e-4/probe/wins}{5/5}
\pndef{e13d/cifar100-20t/er/shared/adaml23e-5-vs-adamw0.05/acc/ci}{[$-$3.4, $-$1.9]}
\pndef{e13d/cifar100-20t/er/shared/adaml23e-5-vs-adamw0.05/acc/diff}{$-$2.7}
\pndef{e13d/cifar100-20t/er/shared/adaml23e-5-vs-adamw0.05/acc/hw}{0.8}
\pndef{e13d/cifar100-20t/er/shared/adaml23e-5-vs-adamw0.05/acc/n}{5}
\pndef{e13d/cifar100-20t/er/shared/adaml23e-5-vs-adamw0.05/acc/p}{$<$0.001}
\pndef{e13d/cifar100-20t/er/shared/adaml23e-5-vs-adamw0.05/acc/wins}{0/5}
\pndef{e13d/cifar100-20t/er/shared/adaml23e-5-vs-adamw0.05/probe/ci}{[$-$2.3, $-$0.9]}
\pndef{e13d/cifar100-20t/er/shared/adaml23e-5-vs-adamw0.05/probe/diff}{$-$1.6}
\pndef{e13d/cifar100-20t/er/shared/adaml23e-5-vs-adamw0.05/probe/hw}{0.7}
\pndef{e13d/cifar100-20t/er/shared/adaml23e-5-vs-adamw0.05/probe/n}{5}
\pndef{e13d/cifar100-20t/er/shared/adaml23e-5-vs-adamw0.05/probe/p}{0.003}
\pndef{e13d/cifar100-20t/er/shared/adaml23e-5-vs-adamw0.05/probe/wins}{0/5}
\pndef{e13d/cifar100-20t/er/shared/adaml23e-5-vs-adamw0.1/acc/ci}{[$-$2.9, $-$2.2]}
\pndef{e13d/cifar100-20t/er/shared/adaml23e-5-vs-adamw0.1/acc/diff}{$-$2.6}
\pndef{e13d/cifar100-20t/er/shared/adaml23e-5-vs-adamw0.1/acc/hw}{0.3}
\pndef{e13d/cifar100-20t/er/shared/adaml23e-5-vs-adamw0.1/acc/n}{5}
\pndef{e13d/cifar100-20t/er/shared/adaml23e-5-vs-adamw0.1/acc/p}{$<$0.001}
\pndef{e13d/cifar100-20t/er/shared/adaml23e-5-vs-adamw0.1/acc/wins}{0/5}
\pndef{e13d/cifar100-20t/er/shared/adaml23e-5-vs-adamw0.1/probe/ci}{[$-$2.3, $-$0.8]}
\pndef{e13d/cifar100-20t/er/shared/adaml23e-5-vs-adamw0.1/probe/diff}{$-$1.6}
\pndef{e13d/cifar100-20t/er/shared/adaml23e-5-vs-adamw0.1/probe/hw}{0.8}
\pndef{e13d/cifar100-20t/er/shared/adaml23e-5-vs-adamw0.1/probe/n}{5}
\pndef{e13d/cifar100-20t/er/shared/adaml23e-5-vs-adamw0.1/probe/p}{0.004}
\pndef{e13d/cifar100-20t/er/shared/adaml23e-5-vs-adamw0.1/probe/wins}{0/5}
\pndef{e13d/cifar100-20t/er/shared/adaml23e-5-vs-adamw1e-2/acc/ci}{[$-$2.9, $-$1.3]}
\pndef{e13d/cifar100-20t/er/shared/adaml23e-5-vs-adamw1e-2/acc/diff}{$-$2.1}
\pndef{e13d/cifar100-20t/er/shared/adaml23e-5-vs-adamw1e-2/acc/hw}{0.8}
\pndef{e13d/cifar100-20t/er/shared/adaml23e-5-vs-adamw1e-2/acc/n}{5}
\pndef{e13d/cifar100-20t/er/shared/adaml23e-5-vs-adamw1e-2/acc/p}{0.002}
\pndef{e13d/cifar100-20t/er/shared/adaml23e-5-vs-adamw1e-2/acc/wins}{0/5}
\pndef{e13d/cifar100-20t/er/shared/adaml23e-5-vs-adamw1e-2/probe/ci}{[$-$1.7, $-$0.7]}
\pndef{e13d/cifar100-20t/er/shared/adaml23e-5-vs-adamw1e-2/probe/diff}{$-$1.2}
\pndef{e13d/cifar100-20t/er/shared/adaml23e-5-vs-adamw1e-2/probe/hw}{0.5}
\pndef{e13d/cifar100-20t/er/shared/adaml23e-5-vs-adamw1e-2/probe/n}{5}
\pndef{e13d/cifar100-20t/er/shared/adaml23e-5-vs-adamw1e-2/probe/p}{0.003}
\pndef{e13d/cifar100-20t/er/shared/adaml23e-5-vs-adamw1e-2/probe/wins}{0/5}
\pndef{e13d/cifar100-20t/er/shared/adaml23e-5-vs-adamw1e-3/acc/ci}{[$-$3.5, $-$1.3]}
\pndef{e13d/cifar100-20t/er/shared/adaml23e-5-vs-adamw1e-3/acc/diff}{$-$2.4}
\pndef{e13d/cifar100-20t/er/shared/adaml23e-5-vs-adamw1e-3/acc/hw}{1.1}
\pndef{e13d/cifar100-20t/er/shared/adaml23e-5-vs-adamw1e-3/acc/n}{5}
\pndef{e13d/cifar100-20t/er/shared/adaml23e-5-vs-adamw1e-3/acc/p}{0.004}
\pndef{e13d/cifar100-20t/er/shared/adaml23e-5-vs-adamw1e-3/acc/wins}{0/5}
\pndef{e13d/cifar100-20t/er/shared/adaml23e-5-vs-adamw1e-3/probe/ci}{[$-$2.1, $-$0.4]}
\pndef{e13d/cifar100-20t/er/shared/adaml23e-5-vs-adamw1e-3/probe/diff}{$-$1.2}
\pndef{e13d/cifar100-20t/er/shared/adaml23e-5-vs-adamw1e-3/probe/hw}{0.9}
\pndef{e13d/cifar100-20t/er/shared/adaml23e-5-vs-adamw1e-3/probe/n}{5}
\pndef{e13d/cifar100-20t/er/shared/adaml23e-5-vs-adamw1e-3/probe/p}{0.017}
\pndef{e13d/cifar100-20t/er/shared/adaml23e-5-vs-adamw1e-3/probe/wins}{0/5}
\pndef{e13d/cifar100-20t/er/shared/adaml23e-5-vs-adamw1e-4/acc/ci}{[$-$3.3, $-$1.6]}
\pndef{e13d/cifar100-20t/er/shared/adaml23e-5-vs-adamw1e-4/acc/diff}{$-$2.5}
\pndef{e13d/cifar100-20t/er/shared/adaml23e-5-vs-adamw1e-4/acc/hw}{0.8}
\pndef{e13d/cifar100-20t/er/shared/adaml23e-5-vs-adamw1e-4/acc/n}{5}
\pndef{e13d/cifar100-20t/er/shared/adaml23e-5-vs-adamw1e-4/acc/p}{0.001}
\pndef{e13d/cifar100-20t/er/shared/adaml23e-5-vs-adamw1e-4/acc/wins}{0/5}
\pndef{e13d/cifar100-20t/er/shared/adaml23e-5-vs-adamw1e-4/probe/ci}{[$-$2.2, $-$0.7]}
\pndef{e13d/cifar100-20t/er/shared/adaml23e-5-vs-adamw1e-4/probe/diff}{$-$1.5}
\pndef{e13d/cifar100-20t/er/shared/adaml23e-5-vs-adamw1e-4/probe/hw}{0.8}
\pndef{e13d/cifar100-20t/er/shared/adaml23e-5-vs-adamw1e-4/probe/n}{5}
\pndef{e13d/cifar100-20t/er/shared/adaml23e-5-vs-adamw1e-4/probe/p}{0.006}
\pndef{e13d/cifar100-20t/er/shared/adaml23e-5-vs-adamw1e-4/probe/wins}{0/5}
\pndef{e13d/cifar100-20t/er/shared/adaml23e-5-vs-sgd1e-4/acc/ci}{[$-$5.2, $-$2.1]}
\pndef{e13d/cifar100-20t/er/shared/adaml23e-5-vs-sgd1e-4/acc/diff}{$-$3.7}
\pndef{e13d/cifar100-20t/er/shared/adaml23e-5-vs-sgd1e-4/acc/hw}{1.5}
\pndef{e13d/cifar100-20t/er/shared/adaml23e-5-vs-sgd1e-4/acc/n}{5}
\pndef{e13d/cifar100-20t/er/shared/adaml23e-5-vs-sgd1e-4/acc/p}{0.003}
\pndef{e13d/cifar100-20t/er/shared/adaml23e-5-vs-sgd1e-4/acc/wins}{0/5}
\pndef{e13d/cifar100-20t/er/shared/adaml23e-5-vs-sgd1e-4/probe/ci}{[$-$2.1, $+$0.3]}
\pndef{e13d/cifar100-20t/er/shared/adaml23e-5-vs-sgd1e-4/probe/diff}{$-$0.9}
\pndef{e13d/cifar100-20t/er/shared/adaml23e-5-vs-sgd1e-4/probe/hw}{1.2}
\pndef{e13d/cifar100-20t/er/shared/adaml23e-5-vs-sgd1e-4/probe/n}{5}
\pndef{e13d/cifar100-20t/er/shared/adaml23e-5-vs-sgd1e-4/probe/p}{0.097}
\pndef{e13d/cifar100-20t/er/shared/adaml23e-5-vs-sgd1e-4/probe/wins}{1/5}
\pndef{e13d/cifar100-20t/er/shared/adaml25e-4-vs-adam0/acc/ci}{[$-$12.1, $-$10.5]}
\pndef{e13d/cifar100-20t/er/shared/adaml25e-4-vs-adam0/acc/diff}{$-$11.3}
\pndef{e13d/cifar100-20t/er/shared/adaml25e-4-vs-adam0/acc/hw}{0.8}
\pndef{e13d/cifar100-20t/er/shared/adaml25e-4-vs-adam0/acc/n}{5}
\pndef{e13d/cifar100-20t/er/shared/adaml25e-4-vs-adam0/acc/p}{$<$0.001}
\pndef{e13d/cifar100-20t/er/shared/adaml25e-4-vs-adam0/acc/wins}{0/5}
\pndef{e13d/cifar100-20t/er/shared/adaml25e-4-vs-adam0/probe/ci}{[$-$7.9, $-$6.0]}
\pndef{e13d/cifar100-20t/er/shared/adaml25e-4-vs-adam0/probe/diff}{$-$6.9}
\pndef{e13d/cifar100-20t/er/shared/adaml25e-4-vs-adam0/probe/hw}{1.0}
\pndef{e13d/cifar100-20t/er/shared/adaml25e-4-vs-adam0/probe/n}{5}
\pndef{e13d/cifar100-20t/er/shared/adaml25e-4-vs-adam0/probe/p}{$<$0.001}
\pndef{e13d/cifar100-20t/er/shared/adaml25e-4-vs-adam0/probe/wins}{0/5}
\pndef{e13d/cifar100-20t/er/shared/adaml25e-4-vs-adaml21e-3/acc/ci}{[$+$3.8, $+$6.9]}
\pndef{e13d/cifar100-20t/er/shared/adaml25e-4-vs-adaml21e-3/acc/diff}{$+$5.3}
\pndef{e13d/cifar100-20t/er/shared/adaml25e-4-vs-adaml21e-3/acc/hw}{1.6}
\pndef{e13d/cifar100-20t/er/shared/adaml25e-4-vs-adaml21e-3/acc/n}{5}
\pndef{e13d/cifar100-20t/er/shared/adaml25e-4-vs-adaml21e-3/acc/p}{$<$0.001}
\pndef{e13d/cifar100-20t/er/shared/adaml25e-4-vs-adaml21e-3/acc/wins}{5/5}
\pndef{e13d/cifar100-20t/er/shared/adaml25e-4-vs-adaml21e-3/probe/ci}{[$+$2.8, $+$5.3]}
\pndef{e13d/cifar100-20t/er/shared/adaml25e-4-vs-adaml21e-3/probe/diff}{$+$4.0}
\pndef{e13d/cifar100-20t/er/shared/adaml25e-4-vs-adaml21e-3/probe/hw}{1.3}
\pndef{e13d/cifar100-20t/er/shared/adaml25e-4-vs-adaml21e-3/probe/n}{5}
\pndef{e13d/cifar100-20t/er/shared/adaml25e-4-vs-adaml21e-3/probe/p}{$<$0.001}
\pndef{e13d/cifar100-20t/er/shared/adaml25e-4-vs-adaml21e-3/probe/wins}{5/5}
\pndef{e13d/cifar100-20t/er/shared/adaml25e-4-vs-adaml21e-4/acc/ci}{[$-$8.9, $-$5.4]}
\pndef{e13d/cifar100-20t/er/shared/adaml25e-4-vs-adaml21e-4/acc/diff}{$-$7.2}
\pndef{e13d/cifar100-20t/er/shared/adaml25e-4-vs-adaml21e-4/acc/hw}{1.7}
\pndef{e13d/cifar100-20t/er/shared/adaml25e-4-vs-adaml21e-4/acc/n}{5}
\pndef{e13d/cifar100-20t/er/shared/adaml25e-4-vs-adaml21e-4/acc/p}{$<$0.001}
\pndef{e13d/cifar100-20t/er/shared/adaml25e-4-vs-adaml21e-4/acc/wins}{0/5}
\pndef{e13d/cifar100-20t/er/shared/adaml25e-4-vs-adaml21e-4/probe/ci}{[$-$5.3, $-$3.6]}
\pndef{e13d/cifar100-20t/er/shared/adaml25e-4-vs-adaml21e-4/probe/diff}{$-$4.5}
\pndef{e13d/cifar100-20t/er/shared/adaml25e-4-vs-adaml21e-4/probe/hw}{0.9}
\pndef{e13d/cifar100-20t/er/shared/adaml25e-4-vs-adaml21e-4/probe/n}{5}
\pndef{e13d/cifar100-20t/er/shared/adaml25e-4-vs-adaml21e-4/probe/p}{$<$0.001}
\pndef{e13d/cifar100-20t/er/shared/adaml25e-4-vs-adaml21e-4/probe/wins}{0/5}
\pndef{e13d/cifar100-20t/er/shared/adaml25e-4-vs-adaml21e-5/acc/ci}{[$-$10.9, $-$8.5]}
\pndef{e13d/cifar100-20t/er/shared/adaml25e-4-vs-adaml21e-5/acc/diff}{$-$9.7}
\pndef{e13d/cifar100-20t/er/shared/adaml25e-4-vs-adaml21e-5/acc/hw}{1.2}
\pndef{e13d/cifar100-20t/er/shared/adaml25e-4-vs-adaml21e-5/acc/n}{5}
\pndef{e13d/cifar100-20t/er/shared/adaml25e-4-vs-adaml21e-5/acc/p}{$<$0.001}
\pndef{e13d/cifar100-20t/er/shared/adaml25e-4-vs-adaml21e-5/acc/wins}{0/5}
\pndef{e13d/cifar100-20t/er/shared/adaml25e-4-vs-adaml21e-5/probe/ci}{[$-$7.3, $-$4.7]}
\pndef{e13d/cifar100-20t/er/shared/adaml25e-4-vs-adaml21e-5/probe/diff}{$-$6.0}
\pndef{e13d/cifar100-20t/er/shared/adaml25e-4-vs-adaml21e-5/probe/hw}{1.3}
\pndef{e13d/cifar100-20t/er/shared/adaml25e-4-vs-adaml21e-5/probe/n}{5}
\pndef{e13d/cifar100-20t/er/shared/adaml25e-4-vs-adaml21e-5/probe/p}{$<$0.001}
\pndef{e13d/cifar100-20t/er/shared/adaml25e-4-vs-adaml21e-5/probe/wins}{0/5}
\pndef{e13d/cifar100-20t/er/shared/adaml25e-4-vs-adaml23e-5/acc/ci}{[$-$10.0, $-$7.9]}
\pndef{e13d/cifar100-20t/er/shared/adaml25e-4-vs-adaml23e-5/acc/diff}{$-$8.9}
\pndef{e13d/cifar100-20t/er/shared/adaml25e-4-vs-adaml23e-5/acc/hw}{1.0}
\pndef{e13d/cifar100-20t/er/shared/adaml25e-4-vs-adaml23e-5/acc/n}{5}
\pndef{e13d/cifar100-20t/er/shared/adaml25e-4-vs-adaml23e-5/acc/p}{$<$0.001}
\pndef{e13d/cifar100-20t/er/shared/adaml25e-4-vs-adaml23e-5/acc/wins}{0/5}
\pndef{e13d/cifar100-20t/er/shared/adaml25e-4-vs-adaml23e-5/probe/ci}{[$-$6.7, $-$4.4]}
\pndef{e13d/cifar100-20t/er/shared/adaml25e-4-vs-adaml23e-5/probe/diff}{$-$5.5}
\pndef{e13d/cifar100-20t/er/shared/adaml25e-4-vs-adaml23e-5/probe/hw}{1.2}
\pndef{e13d/cifar100-20t/er/shared/adaml25e-4-vs-adaml23e-5/probe/n}{5}
\pndef{e13d/cifar100-20t/er/shared/adaml25e-4-vs-adaml23e-5/probe/p}{$<$0.001}
\pndef{e13d/cifar100-20t/er/shared/adaml25e-4-vs-adaml23e-5/probe/wins}{0/5}
\pndef{e13d/cifar100-20t/er/shared/adaml25e-4-vs-adaml2masked5e-4/acc/ci}{[$-$5.8, $-$3.8]}
\pndef{e13d/cifar100-20t/er/shared/adaml25e-4-vs-adaml2masked5e-4/acc/diff}{$-$4.8}
\pndef{e13d/cifar100-20t/er/shared/adaml25e-4-vs-adaml2masked5e-4/acc/hw}{1.0}
\pndef{e13d/cifar100-20t/er/shared/adaml25e-4-vs-adaml2masked5e-4/acc/n}{5}
\pndef{e13d/cifar100-20t/er/shared/adaml25e-4-vs-adaml2masked5e-4/acc/p}{$<$0.001}
\pndef{e13d/cifar100-20t/er/shared/adaml25e-4-vs-adaml2masked5e-4/acc/wins}{0/5}
\pndef{e13d/cifar100-20t/er/shared/adaml25e-4-vs-adaml2masked5e-4/probe/ci}{[$-$4.6, $-$2.2]}
\pndef{e13d/cifar100-20t/er/shared/adaml25e-4-vs-adaml2masked5e-4/probe/diff}{$-$3.4}
\pndef{e13d/cifar100-20t/er/shared/adaml25e-4-vs-adaml2masked5e-4/probe/hw}{1.2}
\pndef{e13d/cifar100-20t/er/shared/adaml25e-4-vs-adaml2masked5e-4/probe/n}{5}
\pndef{e13d/cifar100-20t/er/shared/adaml25e-4-vs-adaml2masked5e-4/probe/p}{0.001}
\pndef{e13d/cifar100-20t/er/shared/adaml25e-4-vs-adaml2masked5e-4/probe/wins}{0/5}
\pndef{e13d/cifar100-20t/er/shared/adaml25e-4-vs-adamw0.05/acc/ci}{[$-$13.0, $-$10.2]}
\pndef{e13d/cifar100-20t/er/shared/adaml25e-4-vs-adamw0.05/acc/diff}{$-$11.6}
\pndef{e13d/cifar100-20t/er/shared/adaml25e-4-vs-adamw0.05/acc/hw}{1.4}
\pndef{e13d/cifar100-20t/er/shared/adaml25e-4-vs-adamw0.05/acc/n}{5}
\pndef{e13d/cifar100-20t/er/shared/adaml25e-4-vs-adamw0.05/acc/p}{$<$0.001}
\pndef{e13d/cifar100-20t/er/shared/adaml25e-4-vs-adamw0.05/acc/wins}{0/5}
\pndef{e13d/cifar100-20t/er/shared/adaml25e-4-vs-adamw0.05/probe/ci}{[$-$8.7, $-$5.7]}
\pndef{e13d/cifar100-20t/er/shared/adaml25e-4-vs-adamw0.05/probe/diff}{$-$7.2}
\pndef{e13d/cifar100-20t/er/shared/adaml25e-4-vs-adamw0.05/probe/hw}{1.5}
\pndef{e13d/cifar100-20t/er/shared/adaml25e-4-vs-adamw0.05/probe/n}{5}
\pndef{e13d/cifar100-20t/er/shared/adaml25e-4-vs-adamw0.05/probe/p}{$<$0.001}
\pndef{e13d/cifar100-20t/er/shared/adaml25e-4-vs-adamw0.05/probe/wins}{0/5}
\pndef{e13d/cifar100-20t/er/shared/adaml25e-4-vs-adamw0.1/acc/ci}{[$-$12.8, $-$10.2]}
\pndef{e13d/cifar100-20t/er/shared/adaml25e-4-vs-adamw0.1/acc/diff}{$-$11.5}
\pndef{e13d/cifar100-20t/er/shared/adaml25e-4-vs-adamw0.1/acc/hw}{1.3}
\pndef{e13d/cifar100-20t/er/shared/adaml25e-4-vs-adamw0.1/acc/n}{5}
\pndef{e13d/cifar100-20t/er/shared/adaml25e-4-vs-adamw0.1/acc/p}{$<$0.001}
\pndef{e13d/cifar100-20t/er/shared/adaml25e-4-vs-adamw0.1/acc/wins}{0/5}
\pndef{e13d/cifar100-20t/er/shared/adaml25e-4-vs-adamw0.1/probe/ci}{[$-$8.4, $-$5.8]}
\pndef{e13d/cifar100-20t/er/shared/adaml25e-4-vs-adamw0.1/probe/diff}{$-$7.1}
\pndef{e13d/cifar100-20t/er/shared/adaml25e-4-vs-adamw0.1/probe/hw}{1.3}
\pndef{e13d/cifar100-20t/er/shared/adaml25e-4-vs-adamw0.1/probe/n}{5}
\pndef{e13d/cifar100-20t/er/shared/adaml25e-4-vs-adamw0.1/probe/p}{$<$0.001}
\pndef{e13d/cifar100-20t/er/shared/adaml25e-4-vs-adamw0.1/probe/wins}{0/5}
\pndef{e13d/cifar100-20t/er/shared/adaml25e-4-vs-adamw1e-2/acc/ci}{[$-$11.6, $-$10.5]}
\pndef{e13d/cifar100-20t/er/shared/adaml25e-4-vs-adamw1e-2/acc/diff}{$-$11.0}
\pndef{e13d/cifar100-20t/er/shared/adaml25e-4-vs-adamw1e-2/acc/hw}{0.5}
\pndef{e13d/cifar100-20t/er/shared/adaml25e-4-vs-adamw1e-2/acc/n}{5}
\pndef{e13d/cifar100-20t/er/shared/adaml25e-4-vs-adamw1e-2/acc/p}{$<$0.001}
\pndef{e13d/cifar100-20t/er/shared/adaml25e-4-vs-adamw1e-2/acc/wins}{0/5}
\pndef{e13d/cifar100-20t/er/shared/adaml25e-4-vs-adamw1e-2/probe/ci}{[$-$7.9, $-$5.7]}
\pndef{e13d/cifar100-20t/er/shared/adaml25e-4-vs-adamw1e-2/probe/diff}{$-$6.8}
\pndef{e13d/cifar100-20t/er/shared/adaml25e-4-vs-adamw1e-2/probe/hw}{1.1}
\pndef{e13d/cifar100-20t/er/shared/adaml25e-4-vs-adamw1e-2/probe/n}{5}
\pndef{e13d/cifar100-20t/er/shared/adaml25e-4-vs-adamw1e-2/probe/p}{$<$0.001}
\pndef{e13d/cifar100-20t/er/shared/adaml25e-4-vs-adamw1e-2/probe/wins}{0/5}
\pndef{e13d/cifar100-20t/er/shared/adaml25e-4-vs-adamw1e-3/acc/ci}{[$-$13.0, $-$9.7]}
\pndef{e13d/cifar100-20t/er/shared/adaml25e-4-vs-adamw1e-3/acc/diff}{$-$11.4}
\pndef{e13d/cifar100-20t/er/shared/adaml25e-4-vs-adamw1e-3/acc/hw}{1.6}
\pndef{e13d/cifar100-20t/er/shared/adaml25e-4-vs-adamw1e-3/acc/n}{5}
\pndef{e13d/cifar100-20t/er/shared/adaml25e-4-vs-adamw1e-3/acc/p}{$<$0.001}
\pndef{e13d/cifar100-20t/er/shared/adaml25e-4-vs-adamw1e-3/acc/wins}{0/5}
\pndef{e13d/cifar100-20t/er/shared/adaml25e-4-vs-adamw1e-3/probe/ci}{[$-$7.6, $-$6.0]}
\pndef{e13d/cifar100-20t/er/shared/adaml25e-4-vs-adamw1e-3/probe/diff}{$-$6.8}
\pndef{e13d/cifar100-20t/er/shared/adaml25e-4-vs-adamw1e-3/probe/hw}{0.8}
\pndef{e13d/cifar100-20t/er/shared/adaml25e-4-vs-adamw1e-3/probe/n}{5}
\pndef{e13d/cifar100-20t/er/shared/adaml25e-4-vs-adamw1e-3/probe/p}{$<$0.001}
\pndef{e13d/cifar100-20t/er/shared/adaml25e-4-vs-adamw1e-3/probe/wins}{0/5}
\pndef{e13d/cifar100-20t/er/shared/adaml25e-4-vs-adamw1e-4/acc/ci}{[$-$12.6, $-$10.2]}
\pndef{e13d/cifar100-20t/er/shared/adaml25e-4-vs-adamw1e-4/acc/diff}{$-$11.4}
\pndef{e13d/cifar100-20t/er/shared/adaml25e-4-vs-adamw1e-4/acc/hw}{1.2}
\pndef{e13d/cifar100-20t/er/shared/adaml25e-4-vs-adamw1e-4/acc/n}{5}
\pndef{e13d/cifar100-20t/er/shared/adaml25e-4-vs-adamw1e-4/acc/p}{$<$0.001}
\pndef{e13d/cifar100-20t/er/shared/adaml25e-4-vs-adamw1e-4/acc/wins}{0/5}
\pndef{e13d/cifar100-20t/er/shared/adaml25e-4-vs-adamw1e-4/probe/ci}{[$-$8.1, $-$6.0]}
\pndef{e13d/cifar100-20t/er/shared/adaml25e-4-vs-adamw1e-4/probe/diff}{$-$7.0}
\pndef{e13d/cifar100-20t/er/shared/adaml25e-4-vs-adamw1e-4/probe/hw}{1.0}
\pndef{e13d/cifar100-20t/er/shared/adaml25e-4-vs-adamw1e-4/probe/n}{5}
\pndef{e13d/cifar100-20t/er/shared/adaml25e-4-vs-adamw1e-4/probe/p}{$<$0.001}
\pndef{e13d/cifar100-20t/er/shared/adaml25e-4-vs-adamw1e-4/probe/wins}{0/5}
\pndef{e13d/cifar100-20t/er/shared/adaml25e-4-vs-sgd1e-4/acc/ci}{[$-$13.9, $-$11.3]}
\pndef{e13d/cifar100-20t/er/shared/adaml25e-4-vs-sgd1e-4/acc/diff}{$-$12.6}
\pndef{e13d/cifar100-20t/er/shared/adaml25e-4-vs-sgd1e-4/acc/hw}{1.3}
\pndef{e13d/cifar100-20t/er/shared/adaml25e-4-vs-sgd1e-4/acc/n}{5}
\pndef{e13d/cifar100-20t/er/shared/adaml25e-4-vs-sgd1e-4/acc/p}{$<$0.001}
\pndef{e13d/cifar100-20t/er/shared/adaml25e-4-vs-sgd1e-4/acc/wins}{0/5}
\pndef{e13d/cifar100-20t/er/shared/adaml25e-4-vs-sgd1e-4/probe/ci}{[$-$8.0, $-$4.9]}
\pndef{e13d/cifar100-20t/er/shared/adaml25e-4-vs-sgd1e-4/probe/diff}{$-$6.5}
\pndef{e13d/cifar100-20t/er/shared/adaml25e-4-vs-sgd1e-4/probe/hw}{1.5}
\pndef{e13d/cifar100-20t/er/shared/adaml25e-4-vs-sgd1e-4/probe/n}{5}
\pndef{e13d/cifar100-20t/er/shared/adaml25e-4-vs-sgd1e-4/probe/p}{$<$0.001}
\pndef{e13d/cifar100-20t/er/shared/adaml25e-4-vs-sgd1e-4/probe/wins}{0/5}
\pndef{e13d/cifar100-20t/er/shared/adaml2masked5e-4-vs-adam0/acc/ci}{[$-$7.4, $-$5.6]}
\pndef{e13d/cifar100-20t/er/shared/adaml2masked5e-4-vs-adam0/acc/diff}{$-$6.5}
\pndef{e13d/cifar100-20t/er/shared/adaml2masked5e-4-vs-adam0/acc/hw}{0.9}
\pndef{e13d/cifar100-20t/er/shared/adaml2masked5e-4-vs-adam0/acc/n}{5}
\pndef{e13d/cifar100-20t/er/shared/adaml2masked5e-4-vs-adam0/acc/p}{$<$0.001}
\pndef{e13d/cifar100-20t/er/shared/adaml2masked5e-4-vs-adam0/acc/wins}{0/5}
\pndef{e13d/cifar100-20t/er/shared/adaml2masked5e-4-vs-adam0/probe/ci}{[$-$4.7, $-$2.4]}
\pndef{e13d/cifar100-20t/er/shared/adaml2masked5e-4-vs-adam0/probe/diff}{$-$3.5}
\pndef{e13d/cifar100-20t/er/shared/adaml2masked5e-4-vs-adam0/probe/hw}{1.2}
\pndef{e13d/cifar100-20t/er/shared/adaml2masked5e-4-vs-adam0/probe/n}{5}
\pndef{e13d/cifar100-20t/er/shared/adaml2masked5e-4-vs-adam0/probe/p}{0.001}
\pndef{e13d/cifar100-20t/er/shared/adaml2masked5e-4-vs-adam0/probe/wins}{0/5}
\pndef{e13d/cifar100-20t/er/shared/adaml2masked5e-4-vs-adaml21e-3/acc/ci}{[$+$8.6, $+$11.7]}
\pndef{e13d/cifar100-20t/er/shared/adaml2masked5e-4-vs-adaml21e-3/acc/diff}{$+$10.1}
\pndef{e13d/cifar100-20t/er/shared/adaml2masked5e-4-vs-adaml21e-3/acc/hw}{1.6}
\pndef{e13d/cifar100-20t/er/shared/adaml2masked5e-4-vs-adaml21e-3/acc/n}{5}
\pndef{e13d/cifar100-20t/er/shared/adaml2masked5e-4-vs-adaml21e-3/acc/p}{$<$0.001}
\pndef{e13d/cifar100-20t/er/shared/adaml2masked5e-4-vs-adaml21e-3/acc/wins}{5/5}
\pndef{e13d/cifar100-20t/er/shared/adaml2masked5e-4-vs-adaml21e-3/probe/ci}{[$+$6.7, $+$8.2]}
\pndef{e13d/cifar100-20t/er/shared/adaml2masked5e-4-vs-adaml21e-3/probe/diff}{$+$7.4}
\pndef{e13d/cifar100-20t/er/shared/adaml2masked5e-4-vs-adaml21e-3/probe/hw}{0.8}
\pndef{e13d/cifar100-20t/er/shared/adaml2masked5e-4-vs-adaml21e-3/probe/n}{5}
\pndef{e13d/cifar100-20t/er/shared/adaml2masked5e-4-vs-adaml21e-3/probe/p}{$<$0.001}
\pndef{e13d/cifar100-20t/er/shared/adaml2masked5e-4-vs-adaml21e-3/probe/wins}{5/5}
\pndef{e13d/cifar100-20t/er/shared/adaml2masked5e-4-vs-adaml21e-4/acc/ci}{[$-$3.2, $-$1.6]}
\pndef{e13d/cifar100-20t/er/shared/adaml2masked5e-4-vs-adaml21e-4/acc/diff}{$-$2.4}
\pndef{e13d/cifar100-20t/er/shared/adaml2masked5e-4-vs-adaml21e-4/acc/hw}{0.8}
\pndef{e13d/cifar100-20t/er/shared/adaml2masked5e-4-vs-adaml21e-4/acc/n}{5}
\pndef{e13d/cifar100-20t/er/shared/adaml2masked5e-4-vs-adaml21e-4/acc/p}{0.001}
\pndef{e13d/cifar100-20t/er/shared/adaml2masked5e-4-vs-adaml21e-4/acc/wins}{0/5}
\pndef{e13d/cifar100-20t/er/shared/adaml2masked5e-4-vs-adaml21e-4/probe/ci}{[$-$1.8, $-$0.4]}
\pndef{e13d/cifar100-20t/er/shared/adaml2masked5e-4-vs-adaml21e-4/probe/diff}{$-$1.1}
\pndef{e13d/cifar100-20t/er/shared/adaml2masked5e-4-vs-adaml21e-4/probe/hw}{0.7}
\pndef{e13d/cifar100-20t/er/shared/adaml2masked5e-4-vs-adaml21e-4/probe/n}{5}
\pndef{e13d/cifar100-20t/er/shared/adaml2masked5e-4-vs-adaml21e-4/probe/p}{0.012}
\pndef{e13d/cifar100-20t/er/shared/adaml2masked5e-4-vs-adaml21e-4/probe/wins}{0/5}
\pndef{e13d/cifar100-20t/er/shared/adaml2masked5e-4-vs-adaml21e-5/acc/ci}{[$-$5.7, $-$4.1]}
\pndef{e13d/cifar100-20t/er/shared/adaml2masked5e-4-vs-adaml21e-5/acc/diff}{$-$4.9}
\pndef{e13d/cifar100-20t/er/shared/adaml2masked5e-4-vs-adaml21e-5/acc/hw}{0.8}
\pndef{e13d/cifar100-20t/er/shared/adaml2masked5e-4-vs-adaml21e-5/acc/n}{5}
\pndef{e13d/cifar100-20t/er/shared/adaml2masked5e-4-vs-adaml21e-5/acc/p}{$<$0.001}
\pndef{e13d/cifar100-20t/er/shared/adaml2masked5e-4-vs-adaml21e-5/acc/wins}{0/5}
\pndef{e13d/cifar100-20t/er/shared/adaml2masked5e-4-vs-adaml21e-5/probe/ci}{[$-$3.7, $-$1.6]}
\pndef{e13d/cifar100-20t/er/shared/adaml2masked5e-4-vs-adaml21e-5/probe/diff}{$-$2.6}
\pndef{e13d/cifar100-20t/er/shared/adaml2masked5e-4-vs-adaml21e-5/probe/hw}{1.1}
\pndef{e13d/cifar100-20t/er/shared/adaml2masked5e-4-vs-adaml21e-5/probe/n}{5}
\pndef{e13d/cifar100-20t/er/shared/adaml2masked5e-4-vs-adaml21e-5/probe/p}{0.002}
\pndef{e13d/cifar100-20t/er/shared/adaml2masked5e-4-vs-adaml21e-5/probe/wins}{0/5}
\pndef{e13d/cifar100-20t/er/shared/adaml2masked5e-4-vs-adaml23e-5/acc/ci}{[$-$4.7, $-$3.5]}
\pndef{e13d/cifar100-20t/er/shared/adaml2masked5e-4-vs-adaml23e-5/acc/diff}{$-$4.1}
\pndef{e13d/cifar100-20t/er/shared/adaml2masked5e-4-vs-adaml23e-5/acc/hw}{0.6}
\pndef{e13d/cifar100-20t/er/shared/adaml2masked5e-4-vs-adaml23e-5/acc/n}{5}
\pndef{e13d/cifar100-20t/er/shared/adaml2masked5e-4-vs-adaml23e-5/acc/p}{$<$0.001}
\pndef{e13d/cifar100-20t/er/shared/adaml2masked5e-4-vs-adaml23e-5/acc/wins}{0/5}
\pndef{e13d/cifar100-20t/er/shared/adaml2masked5e-4-vs-adaml23e-5/probe/ci}{[$-$3.3, $-$1.0]}
\pndef{e13d/cifar100-20t/er/shared/adaml2masked5e-4-vs-adaml23e-5/probe/diff}{$-$2.1}
\pndef{e13d/cifar100-20t/er/shared/adaml2masked5e-4-vs-adaml23e-5/probe/hw}{1.2}
\pndef{e13d/cifar100-20t/er/shared/adaml2masked5e-4-vs-adaml23e-5/probe/n}{5}
\pndef{e13d/cifar100-20t/er/shared/adaml2masked5e-4-vs-adaml23e-5/probe/p}{0.007}
\pndef{e13d/cifar100-20t/er/shared/adaml2masked5e-4-vs-adaml23e-5/probe/wins}{0/5}
\pndef{e13d/cifar100-20t/er/shared/adaml2masked5e-4-vs-adaml25e-4/acc/ci}{[$+$3.8, $+$5.8]}
\pndef{e13d/cifar100-20t/er/shared/adaml2masked5e-4-vs-adaml25e-4/acc/diff}{$+$4.8}
\pndef{e13d/cifar100-20t/er/shared/adaml2masked5e-4-vs-adaml25e-4/acc/hw}{1.0}
\pndef{e13d/cifar100-20t/er/shared/adaml2masked5e-4-vs-adaml25e-4/acc/n}{5}
\pndef{e13d/cifar100-20t/er/shared/adaml2masked5e-4-vs-adaml25e-4/acc/p}{$<$0.001}
\pndef{e13d/cifar100-20t/er/shared/adaml2masked5e-4-vs-adaml25e-4/acc/wins}{5/5}
\pndef{e13d/cifar100-20t/er/shared/adaml2masked5e-4-vs-adaml25e-4/probe/ci}{[$+$2.2, $+$4.6]}
\pndef{e13d/cifar100-20t/er/shared/adaml2masked5e-4-vs-adaml25e-4/probe/diff}{$+$3.4}
\pndef{e13d/cifar100-20t/er/shared/adaml2masked5e-4-vs-adaml25e-4/probe/hw}{1.2}
\pndef{e13d/cifar100-20t/er/shared/adaml2masked5e-4-vs-adaml25e-4/probe/n}{5}
\pndef{e13d/cifar100-20t/er/shared/adaml2masked5e-4-vs-adaml25e-4/probe/p}{0.001}
\pndef{e13d/cifar100-20t/er/shared/adaml2masked5e-4-vs-adaml25e-4/probe/wins}{5/5}
\pndef{e13d/cifar100-20t/er/shared/adaml2masked5e-4-vs-adamw0.05/acc/ci}{[$-$7.7, $-$5.9]}
\pndef{e13d/cifar100-20t/er/shared/adaml2masked5e-4-vs-adamw0.05/acc/diff}{$-$6.8}
\pndef{e13d/cifar100-20t/er/shared/adaml2masked5e-4-vs-adamw0.05/acc/hw}{0.9}
\pndef{e13d/cifar100-20t/er/shared/adaml2masked5e-4-vs-adamw0.05/acc/n}{5}
\pndef{e13d/cifar100-20t/er/shared/adaml2masked5e-4-vs-adamw0.05/acc/p}{$<$0.001}
\pndef{e13d/cifar100-20t/er/shared/adaml2masked5e-4-vs-adamw0.05/acc/wins}{0/5}
\pndef{e13d/cifar100-20t/er/shared/adaml2masked5e-4-vs-adamw0.05/probe/ci}{[$-$4.6, $-$3.0]}
\pndef{e13d/cifar100-20t/er/shared/adaml2masked5e-4-vs-adamw0.05/probe/diff}{$-$3.8}
\pndef{e13d/cifar100-20t/er/shared/adaml2masked5e-4-vs-adamw0.05/probe/hw}{0.8}
\pndef{e13d/cifar100-20t/er/shared/adaml2masked5e-4-vs-adamw0.05/probe/n}{5}
\pndef{e13d/cifar100-20t/er/shared/adaml2masked5e-4-vs-adamw0.05/probe/p}{$<$0.001}
\pndef{e13d/cifar100-20t/er/shared/adaml2masked5e-4-vs-adamw0.05/probe/wins}{0/5}
\pndef{e13d/cifar100-20t/er/shared/adaml2masked5e-4-vs-adamw0.1/acc/ci}{[$-$7.4, $-$6.0]}
\pndef{e13d/cifar100-20t/er/shared/adaml2masked5e-4-vs-adamw0.1/acc/diff}{$-$6.7}
\pndef{e13d/cifar100-20t/er/shared/adaml2masked5e-4-vs-adamw0.1/acc/hw}{0.7}
\pndef{e13d/cifar100-20t/er/shared/adaml2masked5e-4-vs-adamw0.1/acc/n}{5}
\pndef{e13d/cifar100-20t/er/shared/adaml2masked5e-4-vs-adamw0.1/acc/p}{$<$0.001}
\pndef{e13d/cifar100-20t/er/shared/adaml2masked5e-4-vs-adamw0.1/acc/wins}{0/5}
\pndef{e13d/cifar100-20t/er/shared/adaml2masked5e-4-vs-adamw0.1/probe/ci}{[$-$4.3, $-$3.1]}
\pndef{e13d/cifar100-20t/er/shared/adaml2masked5e-4-vs-adamw0.1/probe/diff}{$-$3.7}
\pndef{e13d/cifar100-20t/er/shared/adaml2masked5e-4-vs-adamw0.1/probe/hw}{0.6}
\pndef{e13d/cifar100-20t/er/shared/adaml2masked5e-4-vs-adamw0.1/probe/n}{5}
\pndef{e13d/cifar100-20t/er/shared/adaml2masked5e-4-vs-adamw0.1/probe/p}{$<$0.001}
\pndef{e13d/cifar100-20t/er/shared/adaml2masked5e-4-vs-adamw0.1/probe/wins}{0/5}
\pndef{e13d/cifar100-20t/er/shared/adaml2masked5e-4-vs-adamw1e-2/acc/ci}{[$-$7.2, $-$5.3]}
\pndef{e13d/cifar100-20t/er/shared/adaml2masked5e-4-vs-adamw1e-2/acc/diff}{$-$6.2}
\pndef{e13d/cifar100-20t/er/shared/adaml2masked5e-4-vs-adamw1e-2/acc/hw}{0.9}
\pndef{e13d/cifar100-20t/er/shared/adaml2masked5e-4-vs-adamw1e-2/acc/n}{5}
\pndef{e13d/cifar100-20t/er/shared/adaml2masked5e-4-vs-adamw1e-2/acc/p}{$<$0.001}
\pndef{e13d/cifar100-20t/er/shared/adaml2masked5e-4-vs-adamw1e-2/acc/wins}{0/5}
\pndef{e13d/cifar100-20t/er/shared/adaml2masked5e-4-vs-adamw1e-2/probe/ci}{[$-$4.5, $-$2.2]}
\pndef{e13d/cifar100-20t/er/shared/adaml2masked5e-4-vs-adamw1e-2/probe/diff}{$-$3.4}
\pndef{e13d/cifar100-20t/er/shared/adaml2masked5e-4-vs-adamw1e-2/probe/hw}{1.1}
\pndef{e13d/cifar100-20t/er/shared/adaml2masked5e-4-vs-adamw1e-2/probe/n}{5}
\pndef{e13d/cifar100-20t/er/shared/adaml2masked5e-4-vs-adamw1e-2/probe/p}{0.001}
\pndef{e13d/cifar100-20t/er/shared/adaml2masked5e-4-vs-adamw1e-2/probe/wins}{0/5}
\pndef{e13d/cifar100-20t/er/shared/adaml2masked5e-4-vs-adamw1e-3/acc/ci}{[$-$7.9, $-$5.3]}
\pndef{e13d/cifar100-20t/er/shared/adaml2masked5e-4-vs-adamw1e-3/acc/diff}{$-$6.6}
\pndef{e13d/cifar100-20t/er/shared/adaml2masked5e-4-vs-adamw1e-3/acc/hw}{1.3}
\pndef{e13d/cifar100-20t/er/shared/adaml2masked5e-4-vs-adamw1e-3/acc/n}{5}
\pndef{e13d/cifar100-20t/er/shared/adaml2masked5e-4-vs-adamw1e-3/acc/p}{$<$0.001}
\pndef{e13d/cifar100-20t/er/shared/adaml2masked5e-4-vs-adamw1e-3/acc/wins}{0/5}
\pndef{e13d/cifar100-20t/er/shared/adaml2masked5e-4-vs-adamw1e-3/probe/ci}{[$-$3.9, $-$2.9]}
\pndef{e13d/cifar100-20t/er/shared/adaml2masked5e-4-vs-adamw1e-3/probe/diff}{$-$3.4}
\pndef{e13d/cifar100-20t/er/shared/adaml2masked5e-4-vs-adamw1e-3/probe/hw}{0.5}
\pndef{e13d/cifar100-20t/er/shared/adaml2masked5e-4-vs-adamw1e-3/probe/n}{5}
\pndef{e13d/cifar100-20t/er/shared/adaml2masked5e-4-vs-adamw1e-3/probe/p}{$<$0.001}
\pndef{e13d/cifar100-20t/er/shared/adaml2masked5e-4-vs-adamw1e-3/probe/wins}{0/5}
\pndef{e13d/cifar100-20t/er/shared/adaml2masked5e-4-vs-adamw1e-4/acc/ci}{[$-$7.5, $-$5.7]}
\pndef{e13d/cifar100-20t/er/shared/adaml2masked5e-4-vs-adamw1e-4/acc/diff}{$-$6.6}
\pndef{e13d/cifar100-20t/er/shared/adaml2masked5e-4-vs-adamw1e-4/acc/hw}{0.9}
\pndef{e13d/cifar100-20t/er/shared/adaml2masked5e-4-vs-adamw1e-4/acc/n}{5}
\pndef{e13d/cifar100-20t/er/shared/adaml2masked5e-4-vs-adamw1e-4/acc/p}{$<$0.001}
\pndef{e13d/cifar100-20t/er/shared/adaml2masked5e-4-vs-adamw1e-4/acc/wins}{0/5}
\pndef{e13d/cifar100-20t/er/shared/adaml2masked5e-4-vs-adamw1e-4/probe/ci}{[$-$4.3, $-$2.9]}
\pndef{e13d/cifar100-20t/er/shared/adaml2masked5e-4-vs-adamw1e-4/probe/diff}{$-$3.6}
\pndef{e13d/cifar100-20t/er/shared/adaml2masked5e-4-vs-adamw1e-4/probe/hw}{0.7}
\pndef{e13d/cifar100-20t/er/shared/adaml2masked5e-4-vs-adamw1e-4/probe/n}{5}
\pndef{e13d/cifar100-20t/er/shared/adaml2masked5e-4-vs-adamw1e-4/probe/p}{$<$0.001}
\pndef{e13d/cifar100-20t/er/shared/adaml2masked5e-4-vs-adamw1e-4/probe/wins}{0/5}
\pndef{e13d/cifar100-20t/er/shared/adaml2masked5e-4-vs-sgd1e-4/acc/ci}{[$-$9.4, $-$6.2]}
\pndef{e13d/cifar100-20t/er/shared/adaml2masked5e-4-vs-sgd1e-4/acc/diff}{$-$7.8}
\pndef{e13d/cifar100-20t/er/shared/adaml2masked5e-4-vs-sgd1e-4/acc/hw}{1.6}
\pndef{e13d/cifar100-20t/er/shared/adaml2masked5e-4-vs-sgd1e-4/acc/n}{5}
\pndef{e13d/cifar100-20t/er/shared/adaml2masked5e-4-vs-sgd1e-4/acc/p}{$<$0.001}
\pndef{e13d/cifar100-20t/er/shared/adaml2masked5e-4-vs-sgd1e-4/acc/wins}{0/5}
\pndef{e13d/cifar100-20t/er/shared/adaml2masked5e-4-vs-sgd1e-4/probe/ci}{[$-$4.1, $-$2.0]}
\pndef{e13d/cifar100-20t/er/shared/adaml2masked5e-4-vs-sgd1e-4/probe/diff}{$-$3.1}
\pndef{e13d/cifar100-20t/er/shared/adaml2masked5e-4-vs-sgd1e-4/probe/hw}{1.0}
\pndef{e13d/cifar100-20t/er/shared/adaml2masked5e-4-vs-sgd1e-4/probe/n}{5}
\pndef{e13d/cifar100-20t/er/shared/adaml2masked5e-4-vs-sgd1e-4/probe/p}{0.001}
\pndef{e13d/cifar100-20t/er/shared/adaml2masked5e-4-vs-sgd1e-4/probe/wins}{0/5}
\pndef{e13d/cifar100-20t/er/shared/adamw0.05-vs-adam0/acc/ci}{[$-$0.2, $+$0.6]}
\pndef{e13d/cifar100-20t/er/shared/adamw0.05-vs-adam0/acc/diff}{$+$0.2}
\pndef{e13d/cifar100-20t/er/shared/adamw0.05-vs-adam0/acc/hw}{0.4}
\pndef{e13d/cifar100-20t/er/shared/adamw0.05-vs-adam0/acc/n}{10}
\pndef{e13d/cifar100-20t/er/shared/adamw0.05-vs-adam0/acc/p}{0.311}
\pndef{e13d/cifar100-20t/er/shared/adamw0.05-vs-adam0/acc/wins}{6/10}
\pndef{e13d/cifar100-20t/er/shared/adamw0.05-vs-adam0/probe/ci}{[$-$0.3, $+$0.5]}
\pndef{e13d/cifar100-20t/er/shared/adamw0.05-vs-adam0/probe/diff}{$+$0.1}
\pndef{e13d/cifar100-20t/er/shared/adamw0.05-vs-adam0/probe/hw}{0.4}
\pndef{e13d/cifar100-20t/er/shared/adamw0.05-vs-adam0/probe/n}{10}
\pndef{e13d/cifar100-20t/er/shared/adamw0.05-vs-adam0/probe/p}{0.643}
\pndef{e13d/cifar100-20t/er/shared/adamw0.05-vs-adam0/probe/wins}{5/10}
\pndef{e13d/cifar100-20t/er/shared/adamw0.05-vs-adaml21e-3/acc/ci}{[$+$15.9, $+$17.9]}
\pndef{e13d/cifar100-20t/er/shared/adamw0.05-vs-adaml21e-3/acc/diff}{$+$16.9}
\pndef{e13d/cifar100-20t/er/shared/adamw0.05-vs-adaml21e-3/acc/hw}{1.0}
\pndef{e13d/cifar100-20t/er/shared/adamw0.05-vs-adaml21e-3/acc/n}{5}
\pndef{e13d/cifar100-20t/er/shared/adamw0.05-vs-adaml21e-3/acc/p}{$<$0.001}
\pndef{e13d/cifar100-20t/er/shared/adamw0.05-vs-adaml21e-3/acc/wins}{5/5}
\pndef{e13d/cifar100-20t/er/shared/adamw0.05-vs-adaml21e-3/probe/ci}{[$+$10.7, $+$11.8]}
\pndef{e13d/cifar100-20t/er/shared/adamw0.05-vs-adaml21e-3/probe/diff}{$+$11.2}
\pndef{e13d/cifar100-20t/er/shared/adamw0.05-vs-adaml21e-3/probe/hw}{0.6}
\pndef{e13d/cifar100-20t/er/shared/adamw0.05-vs-adaml21e-3/probe/n}{5}
\pndef{e13d/cifar100-20t/er/shared/adamw0.05-vs-adaml21e-3/probe/p}{$<$0.001}
\pndef{e13d/cifar100-20t/er/shared/adamw0.05-vs-adaml21e-3/probe/wins}{5/5}
\pndef{e13d/cifar100-20t/er/shared/adamw0.05-vs-adaml21e-4/acc/ci}{[$+$3.7, $+$4.7]}
\pndef{e13d/cifar100-20t/er/shared/adamw0.05-vs-adaml21e-4/acc/diff}{$+$4.2}
\pndef{e13d/cifar100-20t/er/shared/adamw0.05-vs-adaml21e-4/acc/hw}{0.5}
\pndef{e13d/cifar100-20t/er/shared/adamw0.05-vs-adaml21e-4/acc/n}{10}
\pndef{e13d/cifar100-20t/er/shared/adamw0.05-vs-adaml21e-4/acc/p}{$<$0.001}
\pndef{e13d/cifar100-20t/er/shared/adamw0.05-vs-adaml21e-4/acc/wins}{10/10}
\pndef{e13d/cifar100-20t/er/shared/adamw0.05-vs-adaml21e-4/probe/ci}{[$+$1.9, $+$2.8]}
\pndef{e13d/cifar100-20t/er/shared/adamw0.05-vs-adaml21e-4/probe/diff}{$+$2.4}
\pndef{e13d/cifar100-20t/er/shared/adamw0.05-vs-adaml21e-4/probe/hw}{0.4}
\pndef{e13d/cifar100-20t/er/shared/adamw0.05-vs-adaml21e-4/probe/n}{10}
\pndef{e13d/cifar100-20t/er/shared/adamw0.05-vs-adaml21e-4/probe/p}{$<$0.001}
\pndef{e13d/cifar100-20t/er/shared/adamw0.05-vs-adaml21e-4/probe/wins}{10/10}
\pndef{e13d/cifar100-20t/er/shared/adamw0.05-vs-adaml21e-5/acc/ci}{[$+$1.3, $+$2.5]}
\pndef{e13d/cifar100-20t/er/shared/adamw0.05-vs-adaml21e-5/acc/diff}{$+$1.9}
\pndef{e13d/cifar100-20t/er/shared/adamw0.05-vs-adaml21e-5/acc/hw}{0.6}
\pndef{e13d/cifar100-20t/er/shared/adamw0.05-vs-adaml21e-5/acc/n}{5}
\pndef{e13d/cifar100-20t/er/shared/adamw0.05-vs-adaml21e-5/acc/p}{$<$0.001}
\pndef{e13d/cifar100-20t/er/shared/adamw0.05-vs-adaml21e-5/acc/wins}{5/5}
\pndef{e13d/cifar100-20t/er/shared/adamw0.05-vs-adaml21e-5/probe/ci}{[$+$0.4, $+$2.0]}
\pndef{e13d/cifar100-20t/er/shared/adamw0.05-vs-adaml21e-5/probe/diff}{$+$1.2}
\pndef{e13d/cifar100-20t/er/shared/adamw0.05-vs-adaml21e-5/probe/hw}{0.8}
\pndef{e13d/cifar100-20t/er/shared/adamw0.05-vs-adaml21e-5/probe/n}{5}
\pndef{e13d/cifar100-20t/er/shared/adamw0.05-vs-adaml21e-5/probe/p}{0.016}
\pndef{e13d/cifar100-20t/er/shared/adamw0.05-vs-adaml21e-5/probe/wins}{5/5}
\pndef{e13d/cifar100-20t/er/shared/adamw0.05-vs-adaml23e-5/acc/ci}{[$+$1.9, $+$3.4]}
\pndef{e13d/cifar100-20t/er/shared/adamw0.05-vs-adaml23e-5/acc/diff}{$+$2.7}
\pndef{e13d/cifar100-20t/er/shared/adamw0.05-vs-adaml23e-5/acc/hw}{0.8}
\pndef{e13d/cifar100-20t/er/shared/adamw0.05-vs-adaml23e-5/acc/n}{5}
\pndef{e13d/cifar100-20t/er/shared/adamw0.05-vs-adaml23e-5/acc/p}{$<$0.001}
\pndef{e13d/cifar100-20t/er/shared/adamw0.05-vs-adaml23e-5/acc/wins}{5/5}
\pndef{e13d/cifar100-20t/er/shared/adamw0.05-vs-adaml23e-5/probe/ci}{[$+$0.9, $+$2.3]}
\pndef{e13d/cifar100-20t/er/shared/adamw0.05-vs-adaml23e-5/probe/diff}{$+$1.6}
\pndef{e13d/cifar100-20t/er/shared/adamw0.05-vs-adaml23e-5/probe/hw}{0.7}
\pndef{e13d/cifar100-20t/er/shared/adamw0.05-vs-adaml23e-5/probe/n}{5}
\pndef{e13d/cifar100-20t/er/shared/adamw0.05-vs-adaml23e-5/probe/p}{0.003}
\pndef{e13d/cifar100-20t/er/shared/adamw0.05-vs-adaml23e-5/probe/wins}{5/5}
\pndef{e13d/cifar100-20t/er/shared/adamw0.05-vs-adaml25e-4/acc/ci}{[$+$10.2, $+$13.0]}
\pndef{e13d/cifar100-20t/er/shared/adamw0.05-vs-adaml25e-4/acc/diff}{$+$11.6}
\pndef{e13d/cifar100-20t/er/shared/adamw0.05-vs-adaml25e-4/acc/hw}{1.4}
\pndef{e13d/cifar100-20t/er/shared/adamw0.05-vs-adaml25e-4/acc/n}{5}
\pndef{e13d/cifar100-20t/er/shared/adamw0.05-vs-adaml25e-4/acc/p}{$<$0.001}
\pndef{e13d/cifar100-20t/er/shared/adamw0.05-vs-adaml25e-4/acc/wins}{5/5}
\pndef{e13d/cifar100-20t/er/shared/adamw0.05-vs-adaml25e-4/probe/ci}{[$+$5.7, $+$8.7]}
\pndef{e13d/cifar100-20t/er/shared/adamw0.05-vs-adaml25e-4/probe/diff}{$+$7.2}
\pndef{e13d/cifar100-20t/er/shared/adamw0.05-vs-adaml25e-4/probe/hw}{1.5}
\pndef{e13d/cifar100-20t/er/shared/adamw0.05-vs-adaml25e-4/probe/n}{5}
\pndef{e13d/cifar100-20t/er/shared/adamw0.05-vs-adaml25e-4/probe/p}{$<$0.001}
\pndef{e13d/cifar100-20t/er/shared/adamw0.05-vs-adaml25e-4/probe/wins}{5/5}
\pndef{e13d/cifar100-20t/er/shared/adamw0.05-vs-adaml2masked5e-4/acc/ci}{[$+$5.9, $+$7.7]}
\pndef{e13d/cifar100-20t/er/shared/adamw0.05-vs-adaml2masked5e-4/acc/diff}{$+$6.8}
\pndef{e13d/cifar100-20t/er/shared/adamw0.05-vs-adaml2masked5e-4/acc/hw}{0.9}
\pndef{e13d/cifar100-20t/er/shared/adamw0.05-vs-adaml2masked5e-4/acc/n}{5}
\pndef{e13d/cifar100-20t/er/shared/adamw0.05-vs-adaml2masked5e-4/acc/p}{$<$0.001}
\pndef{e13d/cifar100-20t/er/shared/adamw0.05-vs-adaml2masked5e-4/acc/wins}{5/5}
\pndef{e13d/cifar100-20t/er/shared/adamw0.05-vs-adaml2masked5e-4/probe/ci}{[$+$3.0, $+$4.6]}
\pndef{e13d/cifar100-20t/er/shared/adamw0.05-vs-adaml2masked5e-4/probe/diff}{$+$3.8}
\pndef{e13d/cifar100-20t/er/shared/adamw0.05-vs-adaml2masked5e-4/probe/hw}{0.8}
\pndef{e13d/cifar100-20t/er/shared/adamw0.05-vs-adaml2masked5e-4/probe/n}{5}
\pndef{e13d/cifar100-20t/er/shared/adamw0.05-vs-adaml2masked5e-4/probe/p}{$<$0.001}
\pndef{e13d/cifar100-20t/er/shared/adamw0.05-vs-adaml2masked5e-4/probe/wins}{5/5}
\pndef{e13d/cifar100-20t/er/shared/adamw0.05-vs-adamw0.1/acc/ci}{[$-$0.4, $+$0.6]}
\pndef{e13d/cifar100-20t/er/shared/adamw0.05-vs-adamw0.1/acc/diff}{$+$0.1}
\pndef{e13d/cifar100-20t/er/shared/adamw0.05-vs-adamw0.1/acc/hw}{0.5}
\pndef{e13d/cifar100-20t/er/shared/adamw0.05-vs-adamw0.1/acc/n}{5}
\pndef{e13d/cifar100-20t/er/shared/adamw0.05-vs-adamw0.1/acc/p}{0.592}
\pndef{e13d/cifar100-20t/er/shared/adamw0.05-vs-adamw0.1/acc/wins}{4/5}
\pndef{e13d/cifar100-20t/er/shared/adamw0.05-vs-adamw0.1/probe/ci}{[$-$0.4, $+$0.5]}
\pndef{e13d/cifar100-20t/er/shared/adamw0.05-vs-adamw0.1/probe/diff}{$+$0.1}
\pndef{e13d/cifar100-20t/er/shared/adamw0.05-vs-adamw0.1/probe/hw}{0.4}
\pndef{e13d/cifar100-20t/er/shared/adamw0.05-vs-adamw0.1/probe/n}{5}
\pndef{e13d/cifar100-20t/er/shared/adamw0.05-vs-adamw0.1/probe/p}{0.674}
\pndef{e13d/cifar100-20t/er/shared/adamw0.05-vs-adamw0.1/probe/wins}{2/5}
\pndef{e13d/cifar100-20t/er/shared/adamw0.05-vs-adamw1e-2/acc/ci}{[$-$0.4, $+$1.5]}
\pndef{e13d/cifar100-20t/er/shared/adamw0.05-vs-adamw1e-2/acc/diff}{$+$0.6}
\pndef{e13d/cifar100-20t/er/shared/adamw0.05-vs-adamw1e-2/acc/hw}{0.9}
\pndef{e13d/cifar100-20t/er/shared/adamw0.05-vs-adamw1e-2/acc/n}{5}
\pndef{e13d/cifar100-20t/er/shared/adamw0.05-vs-adamw1e-2/acc/p}{0.163}
\pndef{e13d/cifar100-20t/er/shared/adamw0.05-vs-adamw1e-2/acc/wins}{4/5}
\pndef{e13d/cifar100-20t/er/shared/adamw0.05-vs-adamw1e-2/probe/ci}{[$-$0.5, $+$1.3]}
\pndef{e13d/cifar100-20t/er/shared/adamw0.05-vs-adamw1e-2/probe/diff}{$+$0.4}
\pndef{e13d/cifar100-20t/er/shared/adamw0.05-vs-adamw1e-2/probe/hw}{0.9}
\pndef{e13d/cifar100-20t/er/shared/adamw0.05-vs-adamw1e-2/probe/n}{5}
\pndef{e13d/cifar100-20t/er/shared/adamw0.05-vs-adamw1e-2/probe/p}{0.269}
\pndef{e13d/cifar100-20t/er/shared/adamw0.05-vs-adamw1e-2/probe/wins}{4/5}
\pndef{e13d/cifar100-20t/er/shared/adamw0.05-vs-adamw1e-3/acc/ci}{[$-$0.4, $+$0.8]}
\pndef{e13d/cifar100-20t/er/shared/adamw0.05-vs-adamw1e-3/acc/diff}{$+$0.2}
\pndef{e13d/cifar100-20t/er/shared/adamw0.05-vs-adamw1e-3/acc/hw}{0.6}
\pndef{e13d/cifar100-20t/er/shared/adamw0.05-vs-adamw1e-3/acc/n}{5}
\pndef{e13d/cifar100-20t/er/shared/adamw0.05-vs-adamw1e-3/acc/p}{0.341}
\pndef{e13d/cifar100-20t/er/shared/adamw0.05-vs-adamw1e-3/acc/wins}{3/5}
\pndef{e13d/cifar100-20t/er/shared/adamw0.05-vs-adamw1e-3/probe/ci}{[$-$0.4, $+$1.2]}
\pndef{e13d/cifar100-20t/er/shared/adamw0.05-vs-adamw1e-3/probe/diff}{$+$0.4}
\pndef{e13d/cifar100-20t/er/shared/adamw0.05-vs-adamw1e-3/probe/hw}{0.8}
\pndef{e13d/cifar100-20t/er/shared/adamw0.05-vs-adamw1e-3/probe/n}{5}
\pndef{e13d/cifar100-20t/er/shared/adamw0.05-vs-adamw1e-3/probe/p}{0.227}
\pndef{e13d/cifar100-20t/er/shared/adamw0.05-vs-adamw1e-3/probe/wins}{4/5}
\pndef{e13d/cifar100-20t/er/shared/adamw0.05-vs-adamw1e-4/acc/ci}{[$-$0.4, $+$0.8]}
\pndef{e13d/cifar100-20t/er/shared/adamw0.05-vs-adamw1e-4/acc/diff}{$+$0.2}
\pndef{e13d/cifar100-20t/er/shared/adamw0.05-vs-adamw1e-4/acc/hw}{0.6}
\pndef{e13d/cifar100-20t/er/shared/adamw0.05-vs-adamw1e-4/acc/n}{5}
\pndef{e13d/cifar100-20t/er/shared/adamw0.05-vs-adamw1e-4/acc/p}{0.389}
\pndef{e13d/cifar100-20t/er/shared/adamw0.05-vs-adamw1e-4/acc/wins}{3/5}
\pndef{e13d/cifar100-20t/er/shared/adamw0.05-vs-adamw1e-4/probe/ci}{[$-$0.6, $+$0.9]}
\pndef{e13d/cifar100-20t/er/shared/adamw0.05-vs-adamw1e-4/probe/diff}{$+$0.2}
\pndef{e13d/cifar100-20t/er/shared/adamw0.05-vs-adamw1e-4/probe/hw}{0.8}
\pndef{e13d/cifar100-20t/er/shared/adamw0.05-vs-adamw1e-4/probe/n}{5}
\pndef{e13d/cifar100-20t/er/shared/adamw0.05-vs-adamw1e-4/probe/p}{0.601}
\pndef{e13d/cifar100-20t/er/shared/adamw0.05-vs-adamw1e-4/probe/wins}{4/5}
\pndef{e13d/cifar100-20t/er/shared/adamw0.05-vs-sgd1e-4/acc/ci}{[$-$2.3, $+$0.3]}
\pndef{e13d/cifar100-20t/er/shared/adamw0.05-vs-sgd1e-4/acc/diff}{$-$1.0}
\pndef{e13d/cifar100-20t/er/shared/adamw0.05-vs-sgd1e-4/acc/hw}{1.3}
\pndef{e13d/cifar100-20t/er/shared/adamw0.05-vs-sgd1e-4/acc/n}{5}
\pndef{e13d/cifar100-20t/er/shared/adamw0.05-vs-sgd1e-4/acc/p}{0.095}
\pndef{e13d/cifar100-20t/er/shared/adamw0.05-vs-sgd1e-4/acc/wins}{1/5}
\pndef{e13d/cifar100-20t/er/shared/adamw0.05-vs-sgd1e-4/probe/ci}{[$-$0.3, $+$1.8]}
\pndef{e13d/cifar100-20t/er/shared/adamw0.05-vs-sgd1e-4/probe/diff}{$+$0.7}
\pndef{e13d/cifar100-20t/er/shared/adamw0.05-vs-sgd1e-4/probe/hw}{1.0}
\pndef{e13d/cifar100-20t/er/shared/adamw0.05-vs-sgd1e-4/probe/n}{5}
\pndef{e13d/cifar100-20t/er/shared/adamw0.05-vs-sgd1e-4/probe/p}{0.121}
\pndef{e13d/cifar100-20t/er/shared/adamw0.05-vs-sgd1e-4/probe/wins}{4/5}
\pndef{e13d/cifar100-20t/er/shared/adamw0.1-vs-adam0/acc/ci}{[$-$0.5, $+$0.9]}
\pndef{e13d/cifar100-20t/er/shared/adamw0.1-vs-adam0/acc/diff}{$+$0.2}
\pndef{e13d/cifar100-20t/er/shared/adamw0.1-vs-adam0/acc/hw}{0.7}
\pndef{e13d/cifar100-20t/er/shared/adamw0.1-vs-adam0/acc/n}{5}
\pndef{e13d/cifar100-20t/er/shared/adamw0.1-vs-adam0/acc/p}{0.520}
\pndef{e13d/cifar100-20t/er/shared/adamw0.1-vs-adam0/acc/wins}{4/5}
\pndef{e13d/cifar100-20t/er/shared/adamw0.1-vs-adam0/probe/ci}{[$-$0.6, $+$1.0]}
\pndef{e13d/cifar100-20t/er/shared/adamw0.1-vs-adam0/probe/diff}{$+$0.2}
\pndef{e13d/cifar100-20t/er/shared/adamw0.1-vs-adam0/probe/hw}{0.8}
\pndef{e13d/cifar100-20t/er/shared/adamw0.1-vs-adam0/probe/n}{5}
\pndef{e13d/cifar100-20t/er/shared/adamw0.1-vs-adam0/probe/p}{0.570}
\pndef{e13d/cifar100-20t/er/shared/adamw0.1-vs-adam0/probe/wins}{3/5}
\pndef{e13d/cifar100-20t/er/shared/adamw0.1-vs-adaml21e-3/acc/ci}{[$+$15.4, $+$18.2]}
\pndef{e13d/cifar100-20t/er/shared/adamw0.1-vs-adaml21e-3/acc/diff}{$+$16.8}
\pndef{e13d/cifar100-20t/er/shared/adamw0.1-vs-adaml21e-3/acc/hw}{1.4}
\pndef{e13d/cifar100-20t/er/shared/adamw0.1-vs-adaml21e-3/acc/n}{5}
\pndef{e13d/cifar100-20t/er/shared/adamw0.1-vs-adaml21e-3/acc/p}{$<$0.001}
\pndef{e13d/cifar100-20t/er/shared/adamw0.1-vs-adaml21e-3/acc/wins}{5/5}
\pndef{e13d/cifar100-20t/er/shared/adamw0.1-vs-adaml21e-3/probe/ci}{[$+$10.8, $+$11.5]}
\pndef{e13d/cifar100-20t/er/shared/adamw0.1-vs-adaml21e-3/probe/diff}{$+$11.2}
\pndef{e13d/cifar100-20t/er/shared/adamw0.1-vs-adaml21e-3/probe/hw}{0.3}
\pndef{e13d/cifar100-20t/er/shared/adamw0.1-vs-adaml21e-3/probe/n}{5}
\pndef{e13d/cifar100-20t/er/shared/adamw0.1-vs-adaml21e-3/probe/p}{$<$0.001}
\pndef{e13d/cifar100-20t/er/shared/adamw0.1-vs-adaml21e-3/probe/wins}{5/5}
\pndef{e13d/cifar100-20t/er/shared/adamw0.1-vs-adaml21e-4/acc/ci}{[$+$3.7, $+$5.0]}
\pndef{e13d/cifar100-20t/er/shared/adamw0.1-vs-adaml21e-4/acc/diff}{$+$4.3}
\pndef{e13d/cifar100-20t/er/shared/adamw0.1-vs-adaml21e-4/acc/hw}{0.7}
\pndef{e13d/cifar100-20t/er/shared/adamw0.1-vs-adaml21e-4/acc/n}{5}
\pndef{e13d/cifar100-20t/er/shared/adamw0.1-vs-adaml21e-4/acc/p}{$<$0.001}
\pndef{e13d/cifar100-20t/er/shared/adamw0.1-vs-adaml21e-4/acc/wins}{5/5}
\pndef{e13d/cifar100-20t/er/shared/adamw0.1-vs-adaml21e-4/probe/ci}{[$+$2.0, $+$3.3]}
\pndef{e13d/cifar100-20t/er/shared/adamw0.1-vs-adaml21e-4/probe/diff}{$+$2.7}
\pndef{e13d/cifar100-20t/er/shared/adamw0.1-vs-adaml21e-4/probe/hw}{0.6}
\pndef{e13d/cifar100-20t/er/shared/adamw0.1-vs-adaml21e-4/probe/n}{5}
\pndef{e13d/cifar100-20t/er/shared/adamw0.1-vs-adaml21e-4/probe/p}{$<$0.001}
\pndef{e13d/cifar100-20t/er/shared/adamw0.1-vs-adaml21e-4/probe/wins}{5/5}
\pndef{e13d/cifar100-20t/er/shared/adamw0.1-vs-adaml21e-5/acc/ci}{[$+$1.6, $+$2.0]}
\pndef{e13d/cifar100-20t/er/shared/adamw0.1-vs-adaml21e-5/acc/diff}{$+$1.8}
\pndef{e13d/cifar100-20t/er/shared/adamw0.1-vs-adaml21e-5/acc/hw}{0.2}
\pndef{e13d/cifar100-20t/er/shared/adamw0.1-vs-adaml21e-5/acc/n}{5}
\pndef{e13d/cifar100-20t/er/shared/adamw0.1-vs-adaml21e-5/acc/p}{$<$0.001}
\pndef{e13d/cifar100-20t/er/shared/adamw0.1-vs-adaml21e-5/acc/wins}{5/5}
\pndef{e13d/cifar100-20t/er/shared/adamw0.1-vs-adaml21e-5/probe/ci}{[$+$0.3, $+$1.9]}
\pndef{e13d/cifar100-20t/er/shared/adamw0.1-vs-adaml21e-5/probe/diff}{$+$1.1}
\pndef{e13d/cifar100-20t/er/shared/adamw0.1-vs-adaml21e-5/probe/hw}{0.8}
\pndef{e13d/cifar100-20t/er/shared/adamw0.1-vs-adaml21e-5/probe/n}{5}
\pndef{e13d/cifar100-20t/er/shared/adamw0.1-vs-adaml21e-5/probe/p}{0.017}
\pndef{e13d/cifar100-20t/er/shared/adamw0.1-vs-adaml21e-5/probe/wins}{5/5}
\pndef{e13d/cifar100-20t/er/shared/adamw0.1-vs-adaml23e-5/acc/ci}{[$+$2.2, $+$2.9]}
\pndef{e13d/cifar100-20t/er/shared/adamw0.1-vs-adaml23e-5/acc/diff}{$+$2.6}
\pndef{e13d/cifar100-20t/er/shared/adamw0.1-vs-adaml23e-5/acc/hw}{0.3}
\pndef{e13d/cifar100-20t/er/shared/adamw0.1-vs-adaml23e-5/acc/n}{5}
\pndef{e13d/cifar100-20t/er/shared/adamw0.1-vs-adaml23e-5/acc/p}{$<$0.001}
\pndef{e13d/cifar100-20t/er/shared/adamw0.1-vs-adaml23e-5/acc/wins}{5/5}
\pndef{e13d/cifar100-20t/er/shared/adamw0.1-vs-adaml23e-5/probe/ci}{[$+$0.8, $+$2.3]}
\pndef{e13d/cifar100-20t/er/shared/adamw0.1-vs-adaml23e-5/probe/diff}{$+$1.6}
\pndef{e13d/cifar100-20t/er/shared/adamw0.1-vs-adaml23e-5/probe/hw}{0.8}
\pndef{e13d/cifar100-20t/er/shared/adamw0.1-vs-adaml23e-5/probe/n}{5}
\pndef{e13d/cifar100-20t/er/shared/adamw0.1-vs-adaml23e-5/probe/p}{0.004}
\pndef{e13d/cifar100-20t/er/shared/adamw0.1-vs-adaml23e-5/probe/wins}{5/5}
\pndef{e13d/cifar100-20t/er/shared/adamw0.1-vs-adaml25e-4/acc/ci}{[$+$10.2, $+$12.8]}
\pndef{e13d/cifar100-20t/er/shared/adamw0.1-vs-adaml25e-4/acc/diff}{$+$11.5}
\pndef{e13d/cifar100-20t/er/shared/adamw0.1-vs-adaml25e-4/acc/hw}{1.3}
\pndef{e13d/cifar100-20t/er/shared/adamw0.1-vs-adaml25e-4/acc/n}{5}
\pndef{e13d/cifar100-20t/er/shared/adamw0.1-vs-adaml25e-4/acc/p}{$<$0.001}
\pndef{e13d/cifar100-20t/er/shared/adamw0.1-vs-adaml25e-4/acc/wins}{5/5}
\pndef{e13d/cifar100-20t/er/shared/adamw0.1-vs-adaml25e-4/probe/ci}{[$+$5.8, $+$8.4]}
\pndef{e13d/cifar100-20t/er/shared/adamw0.1-vs-adaml25e-4/probe/diff}{$+$7.1}
\pndef{e13d/cifar100-20t/er/shared/adamw0.1-vs-adaml25e-4/probe/hw}{1.3}
\pndef{e13d/cifar100-20t/er/shared/adamw0.1-vs-adaml25e-4/probe/n}{5}
\pndef{e13d/cifar100-20t/er/shared/adamw0.1-vs-adaml25e-4/probe/p}{$<$0.001}
\pndef{e13d/cifar100-20t/er/shared/adamw0.1-vs-adaml25e-4/probe/wins}{5/5}
\pndef{e13d/cifar100-20t/er/shared/adamw0.1-vs-adaml2masked5e-4/acc/ci}{[$+$6.0, $+$7.4]}
\pndef{e13d/cifar100-20t/er/shared/adamw0.1-vs-adaml2masked5e-4/acc/diff}{$+$6.7}
\pndef{e13d/cifar100-20t/er/shared/adamw0.1-vs-adaml2masked5e-4/acc/hw}{0.7}
\pndef{e13d/cifar100-20t/er/shared/adamw0.1-vs-adaml2masked5e-4/acc/n}{5}
\pndef{e13d/cifar100-20t/er/shared/adamw0.1-vs-adaml2masked5e-4/acc/p}{$<$0.001}
\pndef{e13d/cifar100-20t/er/shared/adamw0.1-vs-adaml2masked5e-4/acc/wins}{5/5}
\pndef{e13d/cifar100-20t/er/shared/adamw0.1-vs-adaml2masked5e-4/probe/ci}{[$+$3.1, $+$4.3]}
\pndef{e13d/cifar100-20t/er/shared/adamw0.1-vs-adaml2masked5e-4/probe/diff}{$+$3.7}
\pndef{e13d/cifar100-20t/er/shared/adamw0.1-vs-adaml2masked5e-4/probe/hw}{0.6}
\pndef{e13d/cifar100-20t/er/shared/adamw0.1-vs-adaml2masked5e-4/probe/n}{5}
\pndef{e13d/cifar100-20t/er/shared/adamw0.1-vs-adaml2masked5e-4/probe/p}{$<$0.001}
\pndef{e13d/cifar100-20t/er/shared/adamw0.1-vs-adaml2masked5e-4/probe/wins}{5/5}
\pndef{e13d/cifar100-20t/er/shared/adamw0.1-vs-adamw0.05/acc/ci}{[$-$0.6, $+$0.4]}
\pndef{e13d/cifar100-20t/er/shared/adamw0.1-vs-adamw0.05/acc/diff}{$-$0.1}
\pndef{e13d/cifar100-20t/er/shared/adamw0.1-vs-adamw0.05/acc/hw}{0.5}
\pndef{e13d/cifar100-20t/er/shared/adamw0.1-vs-adamw0.05/acc/n}{5}
\pndef{e13d/cifar100-20t/er/shared/adamw0.1-vs-adamw0.05/acc/p}{0.592}
\pndef{e13d/cifar100-20t/er/shared/adamw0.1-vs-adamw0.05/acc/wins}{1/5}
\pndef{e13d/cifar100-20t/er/shared/adamw0.1-vs-adamw0.05/probe/ci}{[$-$0.5, $+$0.4]}
\pndef{e13d/cifar100-20t/er/shared/adamw0.1-vs-adamw0.05/probe/diff}{$-$0.1}
\pndef{e13d/cifar100-20t/er/shared/adamw0.1-vs-adamw0.05/probe/hw}{0.4}
\pndef{e13d/cifar100-20t/er/shared/adamw0.1-vs-adamw0.05/probe/n}{5}
\pndef{e13d/cifar100-20t/er/shared/adamw0.1-vs-adamw0.05/probe/p}{0.674}
\pndef{e13d/cifar100-20t/er/shared/adamw0.1-vs-adamw0.05/probe/wins}{3/5}
\pndef{e13d/cifar100-20t/er/shared/adamw0.1-vs-adamw1e-2/acc/ci}{[$-$0.5, $+$1.4]}
\pndef{e13d/cifar100-20t/er/shared/adamw0.1-vs-adamw1e-2/acc/diff}{$+$0.5}
\pndef{e13d/cifar100-20t/er/shared/adamw0.1-vs-adamw1e-2/acc/hw}{1.0}
\pndef{e13d/cifar100-20t/er/shared/adamw0.1-vs-adamw1e-2/acc/n}{5}
\pndef{e13d/cifar100-20t/er/shared/adamw0.1-vs-adamw1e-2/acc/p}{0.242}
\pndef{e13d/cifar100-20t/er/shared/adamw0.1-vs-adamw1e-2/acc/wins}{3/5}
\pndef{e13d/cifar100-20t/er/shared/adamw0.1-vs-adamw1e-2/probe/ci}{[$-$0.4, $+$1.1]}
\pndef{e13d/cifar100-20t/er/shared/adamw0.1-vs-adamw1e-2/probe/diff}{$+$0.4}
\pndef{e13d/cifar100-20t/er/shared/adamw0.1-vs-adamw1e-2/probe/hw}{0.7}
\pndef{e13d/cifar100-20t/er/shared/adamw0.1-vs-adamw1e-2/probe/n}{5}
\pndef{e13d/cifar100-20t/er/shared/adamw0.1-vs-adamw1e-2/probe/p}{0.248}
\pndef{e13d/cifar100-20t/er/shared/adamw0.1-vs-adamw1e-2/probe/wins}{3/5}
\pndef{e13d/cifar100-20t/er/shared/adamw0.1-vs-adamw1e-3/acc/ci}{[$-$0.7, $+$1.0]}
\pndef{e13d/cifar100-20t/er/shared/adamw0.1-vs-adamw1e-3/acc/diff}{$+$0.1}
\pndef{e13d/cifar100-20t/er/shared/adamw0.1-vs-adamw1e-3/acc/hw}{0.9}
\pndef{e13d/cifar100-20t/er/shared/adamw0.1-vs-adamw1e-3/acc/n}{5}
\pndef{e13d/cifar100-20t/er/shared/adamw0.1-vs-adamw1e-3/acc/p}{0.709}
\pndef{e13d/cifar100-20t/er/shared/adamw0.1-vs-adamw1e-3/acc/wins}{2/5}
\pndef{e13d/cifar100-20t/er/shared/adamw0.1-vs-adamw1e-3/probe/ci}{[$-$0.2, $+$0.9]}
\pndef{e13d/cifar100-20t/er/shared/adamw0.1-vs-adamw1e-3/probe/diff}{$+$0.3}
\pndef{e13d/cifar100-20t/er/shared/adamw0.1-vs-adamw1e-3/probe/hw}{0.5}
\pndef{e13d/cifar100-20t/er/shared/adamw0.1-vs-adamw1e-3/probe/n}{5}
\pndef{e13d/cifar100-20t/er/shared/adamw0.1-vs-adamw1e-3/probe/p}{0.147}
\pndef{e13d/cifar100-20t/er/shared/adamw0.1-vs-adamw1e-3/probe/wins}{4/5}
\pndef{e13d/cifar100-20t/er/shared/adamw0.1-vs-adamw1e-4/acc/ci}{[$-$0.6, $+$0.8]}
\pndef{e13d/cifar100-20t/er/shared/adamw0.1-vs-adamw1e-4/acc/diff}{$+$0.1}
\pndef{e13d/cifar100-20t/er/shared/adamw0.1-vs-adamw1e-4/acc/hw}{0.7}
\pndef{e13d/cifar100-20t/er/shared/adamw0.1-vs-adamw1e-4/acc/n}{5}
\pndef{e13d/cifar100-20t/er/shared/adamw0.1-vs-adamw1e-4/acc/p}{0.694}
\pndef{e13d/cifar100-20t/er/shared/adamw0.1-vs-adamw1e-4/acc/wins}{3/5}
\pndef{e13d/cifar100-20t/er/shared/adamw0.1-vs-adamw1e-4/probe/ci}{[$-$0.4, $+$0.6]}
\pndef{e13d/cifar100-20t/er/shared/adamw0.1-vs-adamw1e-4/probe/diff}{$+$0.1}
\pndef{e13d/cifar100-20t/er/shared/adamw0.1-vs-adamw1e-4/probe/hw}{0.5}
\pndef{e13d/cifar100-20t/er/shared/adamw0.1-vs-adamw1e-4/probe/n}{5}
\pndef{e13d/cifar100-20t/er/shared/adamw0.1-vs-adamw1e-4/probe/p}{0.649}
\pndef{e13d/cifar100-20t/er/shared/adamw0.1-vs-adamw1e-4/probe/wins}{3/5}
\pndef{e13d/cifar100-20t/er/shared/adamw0.1-vs-sgd1e-4/acc/ci}{[$-$2.6, $+$0.4]}
\pndef{e13d/cifar100-20t/er/shared/adamw0.1-vs-sgd1e-4/acc/diff}{$-$1.1}
\pndef{e13d/cifar100-20t/er/shared/adamw0.1-vs-sgd1e-4/acc/hw}{1.5}
\pndef{e13d/cifar100-20t/er/shared/adamw0.1-vs-sgd1e-4/acc/n}{5}
\pndef{e13d/cifar100-20t/er/shared/adamw0.1-vs-sgd1e-4/acc/p}{0.110}
\pndef{e13d/cifar100-20t/er/shared/adamw0.1-vs-sgd1e-4/acc/wins}{1/5}
\pndef{e13d/cifar100-20t/er/shared/adamw0.1-vs-sgd1e-4/probe/ci}{[0.0, $+$1.3]}
\pndef{e13d/cifar100-20t/er/shared/adamw0.1-vs-sgd1e-4/probe/diff}{$+$0.7}
\pndef{e13d/cifar100-20t/er/shared/adamw0.1-vs-sgd1e-4/probe/hw}{0.7}
\pndef{e13d/cifar100-20t/er/shared/adamw0.1-vs-sgd1e-4/probe/n}{5}
\pndef{e13d/cifar100-20t/er/shared/adamw0.1-vs-sgd1e-4/probe/p}{0.054}
\pndef{e13d/cifar100-20t/er/shared/adamw0.1-vs-sgd1e-4/probe/wins}{4/5}
\pndef{e13d/cifar100-20t/er/shared/adamw1e-2-vs-adam0/acc/ci}{[$-$0.9, $+$0.4]}
\pndef{e13d/cifar100-20t/er/shared/adamw1e-2-vs-adam0/acc/diff}{$-$0.3}
\pndef{e13d/cifar100-20t/er/shared/adamw1e-2-vs-adam0/acc/hw}{0.6}
\pndef{e13d/cifar100-20t/er/shared/adamw1e-2-vs-adam0/acc/n}{5}
\pndef{e13d/cifar100-20t/er/shared/adamw1e-2-vs-adam0/acc/p}{0.279}
\pndef{e13d/cifar100-20t/er/shared/adamw1e-2-vs-adam0/acc/wins}{1/5}
\pndef{e13d/cifar100-20t/er/shared/adamw1e-2-vs-adam0/probe/ci}{[$-$0.6, $+$0.3]}
\pndef{e13d/cifar100-20t/er/shared/adamw1e-2-vs-adam0/probe/diff}{$-$0.2}
\pndef{e13d/cifar100-20t/er/shared/adamw1e-2-vs-adam0/probe/hw}{0.4}
\pndef{e13d/cifar100-20t/er/shared/adamw1e-2-vs-adam0/probe/n}{5}
\pndef{e13d/cifar100-20t/er/shared/adamw1e-2-vs-adam0/probe/p}{0.326}
\pndef{e13d/cifar100-20t/er/shared/adamw1e-2-vs-adam0/probe/wins}{2/5}
\pndef{e13d/cifar100-20t/er/shared/adamw1e-2-vs-adaml21e-3/acc/ci}{[$+$15.3, $+$17.4]}
\pndef{e13d/cifar100-20t/er/shared/adamw1e-2-vs-adaml21e-3/acc/diff}{$+$16.3}
\pndef{e13d/cifar100-20t/er/shared/adamw1e-2-vs-adaml21e-3/acc/hw}{1.1}
\pndef{e13d/cifar100-20t/er/shared/adamw1e-2-vs-adaml21e-3/acc/n}{5}
\pndef{e13d/cifar100-20t/er/shared/adamw1e-2-vs-adaml21e-3/acc/p}{$<$0.001}
\pndef{e13d/cifar100-20t/er/shared/adamw1e-2-vs-adaml21e-3/acc/wins}{5/5}
\pndef{e13d/cifar100-20t/er/shared/adamw1e-2-vs-adaml21e-3/probe/ci}{[$+$10.2, $+$11.4]}
\pndef{e13d/cifar100-20t/er/shared/adamw1e-2-vs-adaml21e-3/probe/diff}{$+$10.8}
\pndef{e13d/cifar100-20t/er/shared/adamw1e-2-vs-adaml21e-3/probe/hw}{0.6}
\pndef{e13d/cifar100-20t/er/shared/adamw1e-2-vs-adaml21e-3/probe/n}{5}
\pndef{e13d/cifar100-20t/er/shared/adamw1e-2-vs-adaml21e-3/probe/p}{$<$0.001}
\pndef{e13d/cifar100-20t/er/shared/adamw1e-2-vs-adaml21e-3/probe/wins}{5/5}
\pndef{e13d/cifar100-20t/er/shared/adamw1e-2-vs-adaml21e-4/acc/ci}{[$+$2.3, $+$5.4]}
\pndef{e13d/cifar100-20t/er/shared/adamw1e-2-vs-adaml21e-4/acc/diff}{$+$3.9}
\pndef{e13d/cifar100-20t/er/shared/adamw1e-2-vs-adaml21e-4/acc/hw}{1.5}
\pndef{e13d/cifar100-20t/er/shared/adamw1e-2-vs-adaml21e-4/acc/n}{5}
\pndef{e13d/cifar100-20t/er/shared/adamw1e-2-vs-adaml21e-4/acc/p}{0.002}
\pndef{e13d/cifar100-20t/er/shared/adamw1e-2-vs-adaml21e-4/acc/wins}{5/5}
\pndef{e13d/cifar100-20t/er/shared/adamw1e-2-vs-adaml21e-4/probe/ci}{[$+$1.6, $+$3.0]}
\pndef{e13d/cifar100-20t/er/shared/adamw1e-2-vs-adaml21e-4/probe/diff}{$+$2.3}
\pndef{e13d/cifar100-20t/er/shared/adamw1e-2-vs-adaml21e-4/probe/hw}{0.7}
\pndef{e13d/cifar100-20t/er/shared/adamw1e-2-vs-adaml21e-4/probe/n}{5}
\pndef{e13d/cifar100-20t/er/shared/adamw1e-2-vs-adaml21e-4/probe/p}{$<$0.001}
\pndef{e13d/cifar100-20t/er/shared/adamw1e-2-vs-adaml21e-4/probe/wins}{5/5}
\pndef{e13d/cifar100-20t/er/shared/adamw1e-2-vs-adaml21e-5/acc/ci}{[$+$0.4, $+$2.2]}
\pndef{e13d/cifar100-20t/er/shared/adamw1e-2-vs-adaml21e-5/acc/diff}{$+$1.3}
\pndef{e13d/cifar100-20t/er/shared/adamw1e-2-vs-adaml21e-5/acc/hw}{0.9}
\pndef{e13d/cifar100-20t/er/shared/adamw1e-2-vs-adaml21e-5/acc/n}{5}
\pndef{e13d/cifar100-20t/er/shared/adamw1e-2-vs-adaml21e-5/acc/p}{0.014}
\pndef{e13d/cifar100-20t/er/shared/adamw1e-2-vs-adaml21e-5/acc/wins}{5/5}
\pndef{e13d/cifar100-20t/er/shared/adamw1e-2-vs-adaml21e-5/probe/ci}{[$+$0.2, $+$1.3]}
\pndef{e13d/cifar100-20t/er/shared/adamw1e-2-vs-adaml21e-5/probe/diff}{$+$0.7}
\pndef{e13d/cifar100-20t/er/shared/adamw1e-2-vs-adaml21e-5/probe/hw}{0.6}
\pndef{e13d/cifar100-20t/er/shared/adamw1e-2-vs-adaml21e-5/probe/n}{5}
\pndef{e13d/cifar100-20t/er/shared/adamw1e-2-vs-adaml21e-5/probe/p}{0.024}
\pndef{e13d/cifar100-20t/er/shared/adamw1e-2-vs-adaml21e-5/probe/wins}{5/5}
\pndef{e13d/cifar100-20t/er/shared/adamw1e-2-vs-adaml23e-5/acc/ci}{[$+$1.3, $+$2.9]}
\pndef{e13d/cifar100-20t/er/shared/adamw1e-2-vs-adaml23e-5/acc/diff}{$+$2.1}
\pndef{e13d/cifar100-20t/er/shared/adamw1e-2-vs-adaml23e-5/acc/hw}{0.8}
\pndef{e13d/cifar100-20t/er/shared/adamw1e-2-vs-adaml23e-5/acc/n}{5}
\pndef{e13d/cifar100-20t/er/shared/adamw1e-2-vs-adaml23e-5/acc/p}{0.002}
\pndef{e13d/cifar100-20t/er/shared/adamw1e-2-vs-adaml23e-5/acc/wins}{5/5}
\pndef{e13d/cifar100-20t/er/shared/adamw1e-2-vs-adaml23e-5/probe/ci}{[$+$0.7, $+$1.7]}
\pndef{e13d/cifar100-20t/er/shared/adamw1e-2-vs-adaml23e-5/probe/diff}{$+$1.2}
\pndef{e13d/cifar100-20t/er/shared/adamw1e-2-vs-adaml23e-5/probe/hw}{0.5}
\pndef{e13d/cifar100-20t/er/shared/adamw1e-2-vs-adaml23e-5/probe/n}{5}
\pndef{e13d/cifar100-20t/er/shared/adamw1e-2-vs-adaml23e-5/probe/p}{0.003}
\pndef{e13d/cifar100-20t/er/shared/adamw1e-2-vs-adaml23e-5/probe/wins}{5/5}
\pndef{e13d/cifar100-20t/er/shared/adamw1e-2-vs-adaml25e-4/acc/ci}{[$+$10.5, $+$11.6]}
\pndef{e13d/cifar100-20t/er/shared/adamw1e-2-vs-adaml25e-4/acc/diff}{$+$11.0}
\pndef{e13d/cifar100-20t/er/shared/adamw1e-2-vs-adaml25e-4/acc/hw}{0.5}
\pndef{e13d/cifar100-20t/er/shared/adamw1e-2-vs-adaml25e-4/acc/n}{5}
\pndef{e13d/cifar100-20t/er/shared/adamw1e-2-vs-adaml25e-4/acc/p}{$<$0.001}
\pndef{e13d/cifar100-20t/er/shared/adamw1e-2-vs-adaml25e-4/acc/wins}{5/5}
\pndef{e13d/cifar100-20t/er/shared/adamw1e-2-vs-adaml25e-4/probe/ci}{[$+$5.7, $+$7.9]}
\pndef{e13d/cifar100-20t/er/shared/adamw1e-2-vs-adaml25e-4/probe/diff}{$+$6.8}
\pndef{e13d/cifar100-20t/er/shared/adamw1e-2-vs-adaml25e-4/probe/hw}{1.1}
\pndef{e13d/cifar100-20t/er/shared/adamw1e-2-vs-adaml25e-4/probe/n}{5}
\pndef{e13d/cifar100-20t/er/shared/adamw1e-2-vs-adaml25e-4/probe/p}{$<$0.001}
\pndef{e13d/cifar100-20t/er/shared/adamw1e-2-vs-adaml25e-4/probe/wins}{5/5}
\pndef{e13d/cifar100-20t/er/shared/adamw1e-2-vs-adaml2masked5e-4/acc/ci}{[$+$5.3, $+$7.2]}
\pndef{e13d/cifar100-20t/er/shared/adamw1e-2-vs-adaml2masked5e-4/acc/diff}{$+$6.2}
\pndef{e13d/cifar100-20t/er/shared/adamw1e-2-vs-adaml2masked5e-4/acc/hw}{0.9}
\pndef{e13d/cifar100-20t/er/shared/adamw1e-2-vs-adaml2masked5e-4/acc/n}{5}
\pndef{e13d/cifar100-20t/er/shared/adamw1e-2-vs-adaml2masked5e-4/acc/p}{$<$0.001}
\pndef{e13d/cifar100-20t/er/shared/adamw1e-2-vs-adaml2masked5e-4/acc/wins}{5/5}
\pndef{e13d/cifar100-20t/er/shared/adamw1e-2-vs-adaml2masked5e-4/probe/ci}{[$+$2.2, $+$4.5]}
\pndef{e13d/cifar100-20t/er/shared/adamw1e-2-vs-adaml2masked5e-4/probe/diff}{$+$3.4}
\pndef{e13d/cifar100-20t/er/shared/adamw1e-2-vs-adaml2masked5e-4/probe/hw}{1.1}
\pndef{e13d/cifar100-20t/er/shared/adamw1e-2-vs-adaml2masked5e-4/probe/n}{5}
\pndef{e13d/cifar100-20t/er/shared/adamw1e-2-vs-adaml2masked5e-4/probe/p}{0.001}
\pndef{e13d/cifar100-20t/er/shared/adamw1e-2-vs-adaml2masked5e-4/probe/wins}{5/5}
\pndef{e13d/cifar100-20t/er/shared/adamw1e-2-vs-adamw0.05/acc/ci}{[$-$1.5, $+$0.4]}
\pndef{e13d/cifar100-20t/er/shared/adamw1e-2-vs-adamw0.05/acc/diff}{$-$0.6}
\pndef{e13d/cifar100-20t/er/shared/adamw1e-2-vs-adamw0.05/acc/hw}{0.9}
\pndef{e13d/cifar100-20t/er/shared/adamw1e-2-vs-adamw0.05/acc/n}{5}
\pndef{e13d/cifar100-20t/er/shared/adamw1e-2-vs-adamw0.05/acc/p}{0.163}
\pndef{e13d/cifar100-20t/er/shared/adamw1e-2-vs-adamw0.05/acc/wins}{1/5}
\pndef{e13d/cifar100-20t/er/shared/adamw1e-2-vs-adamw0.05/probe/ci}{[$-$1.3, $+$0.5]}
\pndef{e13d/cifar100-20t/er/shared/adamw1e-2-vs-adamw0.05/probe/diff}{$-$0.4}
\pndef{e13d/cifar100-20t/er/shared/adamw1e-2-vs-adamw0.05/probe/hw}{0.9}
\pndef{e13d/cifar100-20t/er/shared/adamw1e-2-vs-adamw0.05/probe/n}{5}
\pndef{e13d/cifar100-20t/er/shared/adamw1e-2-vs-adamw0.05/probe/p}{0.269}
\pndef{e13d/cifar100-20t/er/shared/adamw1e-2-vs-adamw0.05/probe/wins}{1/5}
\pndef{e13d/cifar100-20t/er/shared/adamw1e-2-vs-adamw0.1/acc/ci}{[$-$1.4, $+$0.5]}
\pndef{e13d/cifar100-20t/er/shared/adamw1e-2-vs-adamw0.1/acc/diff}{$-$0.5}
\pndef{e13d/cifar100-20t/er/shared/adamw1e-2-vs-adamw0.1/acc/hw}{1.0}
\pndef{e13d/cifar100-20t/er/shared/adamw1e-2-vs-adamw0.1/acc/n}{5}
\pndef{e13d/cifar100-20t/er/shared/adamw1e-2-vs-adamw0.1/acc/p}{0.242}
\pndef{e13d/cifar100-20t/er/shared/adamw1e-2-vs-adamw0.1/acc/wins}{2/5}
\pndef{e13d/cifar100-20t/er/shared/adamw1e-2-vs-adamw0.1/probe/ci}{[$-$1.1, $+$0.4]}
\pndef{e13d/cifar100-20t/er/shared/adamw1e-2-vs-adamw0.1/probe/diff}{$-$0.4}
\pndef{e13d/cifar100-20t/er/shared/adamw1e-2-vs-adamw0.1/probe/hw}{0.7}
\pndef{e13d/cifar100-20t/er/shared/adamw1e-2-vs-adamw0.1/probe/n}{5}
\pndef{e13d/cifar100-20t/er/shared/adamw1e-2-vs-adamw0.1/probe/p}{0.248}
\pndef{e13d/cifar100-20t/er/shared/adamw1e-2-vs-adamw0.1/probe/wins}{2/5}
\pndef{e13d/cifar100-20t/er/shared/adamw1e-2-vs-adamw1e-3/acc/ci}{[$-$1.6, $+$0.9]}
\pndef{e13d/cifar100-20t/er/shared/adamw1e-2-vs-adamw1e-3/acc/diff}{$-$0.3}
\pndef{e13d/cifar100-20t/er/shared/adamw1e-2-vs-adamw1e-3/acc/hw}{1.2}
\pndef{e13d/cifar100-20t/er/shared/adamw1e-2-vs-adamw1e-3/acc/n}{5}
\pndef{e13d/cifar100-20t/er/shared/adamw1e-2-vs-adamw1e-3/acc/p}{0.475}
\pndef{e13d/cifar100-20t/er/shared/adamw1e-2-vs-adamw1e-3/acc/wins}{3/5}
\pndef{e13d/cifar100-20t/er/shared/adamw1e-2-vs-adamw1e-3/probe/ci}{[$-$0.8, $+$0.8]}
\pndef{e13d/cifar100-20t/er/shared/adamw1e-2-vs-adamw1e-3/probe/diff}{0.0}
\pndef{e13d/cifar100-20t/er/shared/adamw1e-2-vs-adamw1e-3/probe/hw}{0.8}
\pndef{e13d/cifar100-20t/er/shared/adamw1e-2-vs-adamw1e-3/probe/n}{5}
\pndef{e13d/cifar100-20t/er/shared/adamw1e-2-vs-adamw1e-3/probe/p}{0.995}
\pndef{e13d/cifar100-20t/er/shared/adamw1e-2-vs-adamw1e-3/probe/wins}{2/5}
\pndef{e13d/cifar100-20t/er/shared/adamw1e-2-vs-adamw1e-4/acc/ci}{[$-$1.2, $+$0.5]}
\pndef{e13d/cifar100-20t/er/shared/adamw1e-2-vs-adamw1e-4/acc/diff}{$-$0.4}
\pndef{e13d/cifar100-20t/er/shared/adamw1e-2-vs-adamw1e-4/acc/hw}{0.9}
\pndef{e13d/cifar100-20t/er/shared/adamw1e-2-vs-adamw1e-4/acc/n}{5}
\pndef{e13d/cifar100-20t/er/shared/adamw1e-2-vs-adamw1e-4/acc/p}{0.307}
\pndef{e13d/cifar100-20t/er/shared/adamw1e-2-vs-adamw1e-4/acc/wins}{2/5}
\pndef{e13d/cifar100-20t/er/shared/adamw1e-2-vs-adamw1e-4/probe/ci}{[$-$0.8, $+$0.3]}
\pndef{e13d/cifar100-20t/er/shared/adamw1e-2-vs-adamw1e-4/probe/diff}{$-$0.3}
\pndef{e13d/cifar100-20t/er/shared/adamw1e-2-vs-adamw1e-4/probe/hw}{0.5}
\pndef{e13d/cifar100-20t/er/shared/adamw1e-2-vs-adamw1e-4/probe/n}{5}
\pndef{e13d/cifar100-20t/er/shared/adamw1e-2-vs-adamw1e-4/probe/p}{0.239}
\pndef{e13d/cifar100-20t/er/shared/adamw1e-2-vs-adamw1e-4/probe/wins}{1/5}
\pndef{e13d/cifar100-20t/er/shared/adamw1e-2-vs-sgd1e-4/acc/ci}{[$-$2.6, $-$0.6]}
\pndef{e13d/cifar100-20t/er/shared/adamw1e-2-vs-sgd1e-4/acc/diff}{$-$1.6}
\pndef{e13d/cifar100-20t/er/shared/adamw1e-2-vs-sgd1e-4/acc/hw}{1.0}
\pndef{e13d/cifar100-20t/er/shared/adamw1e-2-vs-sgd1e-4/acc/n}{5}
\pndef{e13d/cifar100-20t/er/shared/adamw1e-2-vs-sgd1e-4/acc/p}{0.012}
\pndef{e13d/cifar100-20t/er/shared/adamw1e-2-vs-sgd1e-4/acc/wins}{0/5}
\pndef{e13d/cifar100-20t/er/shared/adamw1e-2-vs-sgd1e-4/probe/ci}{[$-$0.5, $+$1.1]}
\pndef{e13d/cifar100-20t/er/shared/adamw1e-2-vs-sgd1e-4/probe/diff}{$+$0.3}
\pndef{e13d/cifar100-20t/er/shared/adamw1e-2-vs-sgd1e-4/probe/hw}{0.8}
\pndef{e13d/cifar100-20t/er/shared/adamw1e-2-vs-sgd1e-4/probe/n}{5}
\pndef{e13d/cifar100-20t/er/shared/adamw1e-2-vs-sgd1e-4/probe/p}{0.338}
\pndef{e13d/cifar100-20t/er/shared/adamw1e-2-vs-sgd1e-4/probe/wins}{4/5}
\pndef{e13d/cifar100-20t/er/shared/adamw1e-3-vs-adam0/acc/ci}{[$-$1.1, $+$1.2]}
\pndef{e13d/cifar100-20t/er/shared/adamw1e-3-vs-adam0/acc/diff}{$+$0.1}
\pndef{e13d/cifar100-20t/er/shared/adamw1e-3-vs-adam0/acc/hw}{1.1}
\pndef{e13d/cifar100-20t/er/shared/adamw1e-3-vs-adam0/acc/n}{5}
\pndef{e13d/cifar100-20t/er/shared/adamw1e-3-vs-adam0/acc/p}{0.906}
\pndef{e13d/cifar100-20t/er/shared/adamw1e-3-vs-adam0/acc/wins}{2/5}
\pndef{e13d/cifar100-20t/er/shared/adamw1e-3-vs-adam0/probe/ci}{[$-$0.9, $+$0.6]}
\pndef{e13d/cifar100-20t/er/shared/adamw1e-3-vs-adam0/probe/diff}{$-$0.2}
\pndef{e13d/cifar100-20t/er/shared/adamw1e-3-vs-adam0/probe/hw}{0.8}
\pndef{e13d/cifar100-20t/er/shared/adamw1e-3-vs-adam0/probe/n}{5}
\pndef{e13d/cifar100-20t/er/shared/adamw1e-3-vs-adam0/probe/p}{0.568}
\pndef{e13d/cifar100-20t/er/shared/adamw1e-3-vs-adam0/probe/wins}{1/5}
\pndef{e13d/cifar100-20t/er/shared/adamw1e-3-vs-adaml21e-3/acc/ci}{[$+$15.5, $+$17.9]}
\pndef{e13d/cifar100-20t/er/shared/adamw1e-3-vs-adaml21e-3/acc/diff}{$+$16.7}
\pndef{e13d/cifar100-20t/er/shared/adamw1e-3-vs-adaml21e-3/acc/hw}{1.2}
\pndef{e13d/cifar100-20t/er/shared/adamw1e-3-vs-adaml21e-3/acc/n}{5}
\pndef{e13d/cifar100-20t/er/shared/adamw1e-3-vs-adaml21e-3/acc/p}{$<$0.001}
\pndef{e13d/cifar100-20t/er/shared/adamw1e-3-vs-adaml21e-3/acc/wins}{5/5}
\pndef{e13d/cifar100-20t/er/shared/adamw1e-3-vs-adaml21e-3/probe/ci}{[$+$10.2, $+$11.5]}
\pndef{e13d/cifar100-20t/er/shared/adamw1e-3-vs-adaml21e-3/probe/diff}{$+$10.8}
\pndef{e13d/cifar100-20t/er/shared/adamw1e-3-vs-adaml21e-3/probe/hw}{0.7}
\pndef{e13d/cifar100-20t/er/shared/adamw1e-3-vs-adaml21e-3/probe/n}{5}
\pndef{e13d/cifar100-20t/er/shared/adamw1e-3-vs-adaml21e-3/probe/p}{$<$0.001}
\pndef{e13d/cifar100-20t/er/shared/adamw1e-3-vs-adaml21e-3/probe/wins}{5/5}
\pndef{e13d/cifar100-20t/er/shared/adamw1e-3-vs-adaml21e-4/acc/ci}{[$+$2.9, $+$5.5]}
\pndef{e13d/cifar100-20t/er/shared/adamw1e-3-vs-adaml21e-4/acc/diff}{$+$4.2}
\pndef{e13d/cifar100-20t/er/shared/adamw1e-3-vs-adaml21e-4/acc/hw}{1.3}
\pndef{e13d/cifar100-20t/er/shared/adamw1e-3-vs-adaml21e-4/acc/n}{5}
\pndef{e13d/cifar100-20t/er/shared/adamw1e-3-vs-adaml21e-4/acc/p}{$<$0.001}
\pndef{e13d/cifar100-20t/er/shared/adamw1e-3-vs-adaml21e-4/acc/wins}{5/5}
\pndef{e13d/cifar100-20t/er/shared/adamw1e-3-vs-adaml21e-4/probe/ci}{[$+$1.8, $+$2.8]}
\pndef{e13d/cifar100-20t/er/shared/adamw1e-3-vs-adaml21e-4/probe/diff}{$+$2.3}
\pndef{e13d/cifar100-20t/er/shared/adamw1e-3-vs-adaml21e-4/probe/hw}{0.5}
\pndef{e13d/cifar100-20t/er/shared/adamw1e-3-vs-adaml21e-4/probe/n}{5}
\pndef{e13d/cifar100-20t/er/shared/adamw1e-3-vs-adaml21e-4/probe/p}{$<$0.001}
\pndef{e13d/cifar100-20t/er/shared/adamw1e-3-vs-adaml21e-4/probe/wins}{5/5}
\pndef{e13d/cifar100-20t/er/shared/adamw1e-3-vs-adaml21e-5/acc/ci}{[$+$0.7, $+$2.6]}
\pndef{e13d/cifar100-20t/er/shared/adamw1e-3-vs-adaml21e-5/acc/diff}{$+$1.7}
\pndef{e13d/cifar100-20t/er/shared/adamw1e-3-vs-adaml21e-5/acc/hw}{1.0}
\pndef{e13d/cifar100-20t/er/shared/adamw1e-3-vs-adaml21e-5/acc/n}{5}
\pndef{e13d/cifar100-20t/er/shared/adamw1e-3-vs-adaml21e-5/acc/p}{0.009}
\pndef{e13d/cifar100-20t/er/shared/adamw1e-3-vs-adaml21e-5/acc/wins}{5/5}
\pndef{e13d/cifar100-20t/er/shared/adamw1e-3-vs-adaml21e-5/probe/ci}{[$-$0.2, $+$1.7]}
\pndef{e13d/cifar100-20t/er/shared/adamw1e-3-vs-adaml21e-5/probe/diff}{$+$0.7}
\pndef{e13d/cifar100-20t/er/shared/adamw1e-3-vs-adaml21e-5/probe/hw}{0.9}
\pndef{e13d/cifar100-20t/er/shared/adamw1e-3-vs-adaml21e-5/probe/n}{5}
\pndef{e13d/cifar100-20t/er/shared/adamw1e-3-vs-adaml21e-5/probe/p}{0.094}
\pndef{e13d/cifar100-20t/er/shared/adamw1e-3-vs-adaml21e-5/probe/wins}{4/5}
\pndef{e13d/cifar100-20t/er/shared/adamw1e-3-vs-adaml23e-5/acc/ci}{[$+$1.3, $+$3.5]}
\pndef{e13d/cifar100-20t/er/shared/adamw1e-3-vs-adaml23e-5/acc/diff}{$+$2.4}
\pndef{e13d/cifar100-20t/er/shared/adamw1e-3-vs-adaml23e-5/acc/hw}{1.1}
\pndef{e13d/cifar100-20t/er/shared/adamw1e-3-vs-adaml23e-5/acc/n}{5}
\pndef{e13d/cifar100-20t/er/shared/adamw1e-3-vs-adaml23e-5/acc/p}{0.004}
\pndef{e13d/cifar100-20t/er/shared/adamw1e-3-vs-adaml23e-5/acc/wins}{5/5}
\pndef{e13d/cifar100-20t/er/shared/adamw1e-3-vs-adaml23e-5/probe/ci}{[$+$0.4, $+$2.1]}
\pndef{e13d/cifar100-20t/er/shared/adamw1e-3-vs-adaml23e-5/probe/diff}{$+$1.2}
\pndef{e13d/cifar100-20t/er/shared/adamw1e-3-vs-adaml23e-5/probe/hw}{0.9}
\pndef{e13d/cifar100-20t/er/shared/adamw1e-3-vs-adaml23e-5/probe/n}{5}
\pndef{e13d/cifar100-20t/er/shared/adamw1e-3-vs-adaml23e-5/probe/p}{0.017}
\pndef{e13d/cifar100-20t/er/shared/adamw1e-3-vs-adaml23e-5/probe/wins}{5/5}
\pndef{e13d/cifar100-20t/er/shared/adamw1e-3-vs-adaml25e-4/acc/ci}{[$+$9.7, $+$13.0]}
\pndef{e13d/cifar100-20t/er/shared/adamw1e-3-vs-adaml25e-4/acc/diff}{$+$11.4}
\pndef{e13d/cifar100-20t/er/shared/adamw1e-3-vs-adaml25e-4/acc/hw}{1.6}
\pndef{e13d/cifar100-20t/er/shared/adamw1e-3-vs-adaml25e-4/acc/n}{5}
\pndef{e13d/cifar100-20t/er/shared/adamw1e-3-vs-adaml25e-4/acc/p}{$<$0.001}
\pndef{e13d/cifar100-20t/er/shared/adamw1e-3-vs-adaml25e-4/acc/wins}{5/5}
\pndef{e13d/cifar100-20t/er/shared/adamw1e-3-vs-adaml25e-4/probe/ci}{[$+$6.0, $+$7.6]}
\pndef{e13d/cifar100-20t/er/shared/adamw1e-3-vs-adaml25e-4/probe/diff}{$+$6.8}
\pndef{e13d/cifar100-20t/er/shared/adamw1e-3-vs-adaml25e-4/probe/hw}{0.8}
\pndef{e13d/cifar100-20t/er/shared/adamw1e-3-vs-adaml25e-4/probe/n}{5}
\pndef{e13d/cifar100-20t/er/shared/adamw1e-3-vs-adaml25e-4/probe/p}{$<$0.001}
\pndef{e13d/cifar100-20t/er/shared/adamw1e-3-vs-adaml25e-4/probe/wins}{5/5}
\pndef{e13d/cifar100-20t/er/shared/adamw1e-3-vs-adaml2masked5e-4/acc/ci}{[$+$5.3, $+$7.9]}
\pndef{e13d/cifar100-20t/er/shared/adamw1e-3-vs-adaml2masked5e-4/acc/diff}{$+$6.6}
\pndef{e13d/cifar100-20t/er/shared/adamw1e-3-vs-adaml2masked5e-4/acc/hw}{1.3}
\pndef{e13d/cifar100-20t/er/shared/adamw1e-3-vs-adaml2masked5e-4/acc/n}{5}
\pndef{e13d/cifar100-20t/er/shared/adamw1e-3-vs-adaml2masked5e-4/acc/p}{$<$0.001}
\pndef{e13d/cifar100-20t/er/shared/adamw1e-3-vs-adaml2masked5e-4/acc/wins}{5/5}
\pndef{e13d/cifar100-20t/er/shared/adamw1e-3-vs-adaml2masked5e-4/probe/ci}{[$+$2.9, $+$3.9]}
\pndef{e13d/cifar100-20t/er/shared/adamw1e-3-vs-adaml2masked5e-4/probe/diff}{$+$3.4}
\pndef{e13d/cifar100-20t/er/shared/adamw1e-3-vs-adaml2masked5e-4/probe/hw}{0.5}
\pndef{e13d/cifar100-20t/er/shared/adamw1e-3-vs-adaml2masked5e-4/probe/n}{5}
\pndef{e13d/cifar100-20t/er/shared/adamw1e-3-vs-adaml2masked5e-4/probe/p}{$<$0.001}
\pndef{e13d/cifar100-20t/er/shared/adamw1e-3-vs-adaml2masked5e-4/probe/wins}{5/5}
\pndef{e13d/cifar100-20t/er/shared/adamw1e-3-vs-adamw0.05/acc/ci}{[$-$0.8, $+$0.4]}
\pndef{e13d/cifar100-20t/er/shared/adamw1e-3-vs-adamw0.05/acc/diff}{$-$0.2}
\pndef{e13d/cifar100-20t/er/shared/adamw1e-3-vs-adamw0.05/acc/hw}{0.6}
\pndef{e13d/cifar100-20t/er/shared/adamw1e-3-vs-adamw0.05/acc/n}{5}
\pndef{e13d/cifar100-20t/er/shared/adamw1e-3-vs-adamw0.05/acc/p}{0.341}
\pndef{e13d/cifar100-20t/er/shared/adamw1e-3-vs-adamw0.05/acc/wins}{2/5}
\pndef{e13d/cifar100-20t/er/shared/adamw1e-3-vs-adamw0.05/probe/ci}{[$-$1.2, $+$0.4]}
\pndef{e13d/cifar100-20t/er/shared/adamw1e-3-vs-adamw0.05/probe/diff}{$-$0.4}
\pndef{e13d/cifar100-20t/er/shared/adamw1e-3-vs-adamw0.05/probe/hw}{0.8}
\pndef{e13d/cifar100-20t/er/shared/adamw1e-3-vs-adamw0.05/probe/n}{5}
\pndef{e13d/cifar100-20t/er/shared/adamw1e-3-vs-adamw0.05/probe/p}{0.227}
\pndef{e13d/cifar100-20t/er/shared/adamw1e-3-vs-adamw0.05/probe/wins}{1/5}
\pndef{e13d/cifar100-20t/er/shared/adamw1e-3-vs-adamw0.1/acc/ci}{[$-$1.0, $+$0.7]}
\pndef{e13d/cifar100-20t/er/shared/adamw1e-3-vs-adamw0.1/acc/diff}{$-$0.1}
\pndef{e13d/cifar100-20t/er/shared/adamw1e-3-vs-adamw0.1/acc/hw}{0.9}
\pndef{e13d/cifar100-20t/er/shared/adamw1e-3-vs-adamw0.1/acc/n}{5}
\pndef{e13d/cifar100-20t/er/shared/adamw1e-3-vs-adamw0.1/acc/p}{0.709}
\pndef{e13d/cifar100-20t/er/shared/adamw1e-3-vs-adamw0.1/acc/wins}{3/5}
\pndef{e13d/cifar100-20t/er/shared/adamw1e-3-vs-adamw0.1/probe/ci}{[$-$0.9, $+$0.2]}
\pndef{e13d/cifar100-20t/er/shared/adamw1e-3-vs-adamw0.1/probe/diff}{$-$0.3}
\pndef{e13d/cifar100-20t/er/shared/adamw1e-3-vs-adamw0.1/probe/hw}{0.5}
\pndef{e13d/cifar100-20t/er/shared/adamw1e-3-vs-adamw0.1/probe/n}{5}
\pndef{e13d/cifar100-20t/er/shared/adamw1e-3-vs-adamw0.1/probe/p}{0.147}
\pndef{e13d/cifar100-20t/er/shared/adamw1e-3-vs-adamw0.1/probe/wins}{1/5}
\pndef{e13d/cifar100-20t/er/shared/adamw1e-3-vs-adamw1e-2/acc/ci}{[$-$0.9, $+$1.6]}
\pndef{e13d/cifar100-20t/er/shared/adamw1e-3-vs-adamw1e-2/acc/diff}{$+$0.3}
\pndef{e13d/cifar100-20t/er/shared/adamw1e-3-vs-adamw1e-2/acc/hw}{1.2}
\pndef{e13d/cifar100-20t/er/shared/adamw1e-3-vs-adamw1e-2/acc/n}{5}
\pndef{e13d/cifar100-20t/er/shared/adamw1e-3-vs-adamw1e-2/acc/p}{0.475}
\pndef{e13d/cifar100-20t/er/shared/adamw1e-3-vs-adamw1e-2/acc/wins}{2/5}
\pndef{e13d/cifar100-20t/er/shared/adamw1e-3-vs-adamw1e-2/probe/ci}{[$-$0.8, $+$0.8]}
\pndef{e13d/cifar100-20t/er/shared/adamw1e-3-vs-adamw1e-2/probe/diff}{0.0}
\pndef{e13d/cifar100-20t/er/shared/adamw1e-3-vs-adamw1e-2/probe/hw}{0.8}
\pndef{e13d/cifar100-20t/er/shared/adamw1e-3-vs-adamw1e-2/probe/n}{5}
\pndef{e13d/cifar100-20t/er/shared/adamw1e-3-vs-adamw1e-2/probe/p}{0.995}
\pndef{e13d/cifar100-20t/er/shared/adamw1e-3-vs-adamw1e-2/probe/wins}{3/5}
\pndef{e13d/cifar100-20t/er/shared/adamw1e-3-vs-adamw1e-4/acc/ci}{[$-$0.6, $+$0.5]}
\pndef{e13d/cifar100-20t/er/shared/adamw1e-3-vs-adamw1e-4/acc/diff}{0.0}
\pndef{e13d/cifar100-20t/er/shared/adamw1e-3-vs-adamw1e-4/acc/hw}{0.5}
\pndef{e13d/cifar100-20t/er/shared/adamw1e-3-vs-adamw1e-4/acc/n}{5}
\pndef{e13d/cifar100-20t/er/shared/adamw1e-3-vs-adamw1e-4/acc/p}{0.914}
\pndef{e13d/cifar100-20t/er/shared/adamw1e-3-vs-adamw1e-4/acc/wins}{1/5}
\pndef{e13d/cifar100-20t/er/shared/adamw1e-3-vs-adamw1e-4/probe/ci}{[$-$0.8, $+$0.3]}
\pndef{e13d/cifar100-20t/er/shared/adamw1e-3-vs-adamw1e-4/probe/diff}{$-$0.3}
\pndef{e13d/cifar100-20t/er/shared/adamw1e-3-vs-adamw1e-4/probe/hw}{0.5}
\pndef{e13d/cifar100-20t/er/shared/adamw1e-3-vs-adamw1e-4/probe/n}{5}
\pndef{e13d/cifar100-20t/er/shared/adamw1e-3-vs-adamw1e-4/probe/p}{0.244}
\pndef{e13d/cifar100-20t/er/shared/adamw1e-3-vs-adamw1e-4/probe/wins}{2/5}
\pndef{e13d/cifar100-20t/er/shared/adamw1e-3-vs-sgd1e-4/acc/ci}{[$-$2.3, $-$0.2]}
\pndef{e13d/cifar100-20t/er/shared/adamw1e-3-vs-sgd1e-4/acc/diff}{$-$1.2}
\pndef{e13d/cifar100-20t/er/shared/adamw1e-3-vs-sgd1e-4/acc/hw}{1.0}
\pndef{e13d/cifar100-20t/er/shared/adamw1e-3-vs-sgd1e-4/acc/n}{5}
\pndef{e13d/cifar100-20t/er/shared/adamw1e-3-vs-sgd1e-4/acc/p}{0.031}
\pndef{e13d/cifar100-20t/er/shared/adamw1e-3-vs-sgd1e-4/acc/wins}{0/5}
\pndef{e13d/cifar100-20t/er/shared/adamw1e-3-vs-sgd1e-4/probe/ci}{[$-$0.6, $+$1.3]}
\pndef{e13d/cifar100-20t/er/shared/adamw1e-3-vs-sgd1e-4/probe/diff}{$+$0.3}
\pndef{e13d/cifar100-20t/er/shared/adamw1e-3-vs-sgd1e-4/probe/hw}{0.9}
\pndef{e13d/cifar100-20t/er/shared/adamw1e-3-vs-sgd1e-4/probe/n}{5}
\pndef{e13d/cifar100-20t/er/shared/adamw1e-3-vs-sgd1e-4/probe/p}{0.403}
\pndef{e13d/cifar100-20t/er/shared/adamw1e-3-vs-sgd1e-4/probe/wins}{3/5}
\pndef{e13d/cifar100-20t/er/shared/adamw1e-4-vs-adam0/acc/ci}{[$-$0.7, $+$0.9]}
\pndef{e13d/cifar100-20t/er/shared/adamw1e-4-vs-adam0/acc/diff}{$+$0.1}
\pndef{e13d/cifar100-20t/er/shared/adamw1e-4-vs-adam0/acc/hw}{0.8}
\pndef{e13d/cifar100-20t/er/shared/adamw1e-4-vs-adam0/acc/n}{5}
\pndef{e13d/cifar100-20t/er/shared/adamw1e-4-vs-adam0/acc/p}{0.814}
\pndef{e13d/cifar100-20t/er/shared/adamw1e-4-vs-adam0/acc/wins}{3/5}
\pndef{e13d/cifar100-20t/er/shared/adamw1e-4-vs-adam0/probe/ci}{[$-$0.7, $+$0.9]}
\pndef{e13d/cifar100-20t/er/shared/adamw1e-4-vs-adam0/probe/diff}{$+$0.1}
\pndef{e13d/cifar100-20t/er/shared/adamw1e-4-vs-adam0/probe/hw}{0.8}
\pndef{e13d/cifar100-20t/er/shared/adamw1e-4-vs-adam0/probe/n}{5}
\pndef{e13d/cifar100-20t/er/shared/adamw1e-4-vs-adam0/probe/p}{0.748}
\pndef{e13d/cifar100-20t/er/shared/adamw1e-4-vs-adam0/probe/wins}{3/5}
\pndef{e13d/cifar100-20t/er/shared/adamw1e-4-vs-adaml21e-3/acc/ci}{[$+$15.5, $+$17.9]}
\pndef{e13d/cifar100-20t/er/shared/adamw1e-4-vs-adaml21e-3/acc/diff}{$+$16.7}
\pndef{e13d/cifar100-20t/er/shared/adamw1e-4-vs-adaml21e-3/acc/hw}{1.2}
\pndef{e13d/cifar100-20t/er/shared/adamw1e-4-vs-adaml21e-3/acc/n}{5}
\pndef{e13d/cifar100-20t/er/shared/adamw1e-4-vs-adaml21e-3/acc/p}{$<$0.001}
\pndef{e13d/cifar100-20t/er/shared/adamw1e-4-vs-adaml21e-3/acc/wins}{5/5}
\pndef{e13d/cifar100-20t/er/shared/adamw1e-4-vs-adaml21e-3/probe/ci}{[$+$10.8, $+$11.4]}
\pndef{e13d/cifar100-20t/er/shared/adamw1e-4-vs-adaml21e-3/probe/diff}{$+$11.1}
\pndef{e13d/cifar100-20t/er/shared/adamw1e-4-vs-adaml21e-3/probe/hw}{0.3}
\pndef{e13d/cifar100-20t/er/shared/adamw1e-4-vs-adaml21e-3/probe/n}{5}
\pndef{e13d/cifar100-20t/er/shared/adamw1e-4-vs-adaml21e-3/probe/p}{$<$0.001}
\pndef{e13d/cifar100-20t/er/shared/adamw1e-4-vs-adaml21e-3/probe/wins}{5/5}
\pndef{e13d/cifar100-20t/er/shared/adamw1e-4-vs-adaml21e-4/acc/ci}{[$+$3.1, $+$5.4]}
\pndef{e13d/cifar100-20t/er/shared/adamw1e-4-vs-adaml21e-4/acc/diff}{$+$4.2}
\pndef{e13d/cifar100-20t/er/shared/adamw1e-4-vs-adaml21e-4/acc/hw}{1.2}
\pndef{e13d/cifar100-20t/er/shared/adamw1e-4-vs-adaml21e-4/acc/n}{5}
\pndef{e13d/cifar100-20t/er/shared/adamw1e-4-vs-adaml21e-4/acc/p}{$<$0.001}
\pndef{e13d/cifar100-20t/er/shared/adamw1e-4-vs-adaml21e-4/acc/wins}{5/5}
\pndef{e13d/cifar100-20t/er/shared/adamw1e-4-vs-adaml21e-4/probe/ci}{[$+$2.1, $+$3.1]}
\pndef{e13d/cifar100-20t/er/shared/adamw1e-4-vs-adaml21e-4/probe/diff}{$+$2.6}
\pndef{e13d/cifar100-20t/er/shared/adamw1e-4-vs-adaml21e-4/probe/hw}{0.5}
\pndef{e13d/cifar100-20t/er/shared/adamw1e-4-vs-adaml21e-4/probe/n}{5}
\pndef{e13d/cifar100-20t/er/shared/adamw1e-4-vs-adaml21e-4/probe/p}{$<$0.001}
\pndef{e13d/cifar100-20t/er/shared/adamw1e-4-vs-adaml21e-4/probe/wins}{5/5}
\pndef{e13d/cifar100-20t/er/shared/adamw1e-4-vs-adaml21e-5/acc/ci}{[$+$0.9, $+$2.5]}
\pndef{e13d/cifar100-20t/er/shared/adamw1e-4-vs-adaml21e-5/acc/diff}{$+$1.7}
\pndef{e13d/cifar100-20t/er/shared/adamw1e-4-vs-adaml21e-5/acc/hw}{0.8}
\pndef{e13d/cifar100-20t/er/shared/adamw1e-4-vs-adaml21e-5/acc/n}{5}
\pndef{e13d/cifar100-20t/er/shared/adamw1e-4-vs-adaml21e-5/acc/p}{0.005}
\pndef{e13d/cifar100-20t/er/shared/adamw1e-4-vs-adaml21e-5/acc/wins}{5/5}
\pndef{e13d/cifar100-20t/er/shared/adamw1e-4-vs-adaml21e-5/probe/ci}{[$+$0.5, $+$1.5]}
\pndef{e13d/cifar100-20t/er/shared/adamw1e-4-vs-adaml21e-5/probe/diff}{$+$1.0}
\pndef{e13d/cifar100-20t/er/shared/adamw1e-4-vs-adaml21e-5/probe/hw}{0.5}
\pndef{e13d/cifar100-20t/er/shared/adamw1e-4-vs-adaml21e-5/probe/n}{5}
\pndef{e13d/cifar100-20t/er/shared/adamw1e-4-vs-adaml21e-5/probe/p}{0.005}
\pndef{e13d/cifar100-20t/er/shared/adamw1e-4-vs-adaml21e-5/probe/wins}{5/5}
\pndef{e13d/cifar100-20t/er/shared/adamw1e-4-vs-adaml23e-5/acc/ci}{[$+$1.6, $+$3.3]}
\pndef{e13d/cifar100-20t/er/shared/adamw1e-4-vs-adaml23e-5/acc/diff}{$+$2.5}
\pndef{e13d/cifar100-20t/er/shared/adamw1e-4-vs-adaml23e-5/acc/hw}{0.8}
\pndef{e13d/cifar100-20t/er/shared/adamw1e-4-vs-adaml23e-5/acc/n}{5}
\pndef{e13d/cifar100-20t/er/shared/adamw1e-4-vs-adaml23e-5/acc/p}{0.001}
\pndef{e13d/cifar100-20t/er/shared/adamw1e-4-vs-adaml23e-5/acc/wins}{5/5}
\pndef{e13d/cifar100-20t/er/shared/adamw1e-4-vs-adaml23e-5/probe/ci}{[$+$0.7, $+$2.2]}
\pndef{e13d/cifar100-20t/er/shared/adamw1e-4-vs-adaml23e-5/probe/diff}{$+$1.5}
\pndef{e13d/cifar100-20t/er/shared/adamw1e-4-vs-adaml23e-5/probe/hw}{0.8}
\pndef{e13d/cifar100-20t/er/shared/adamw1e-4-vs-adaml23e-5/probe/n}{5}
\pndef{e13d/cifar100-20t/er/shared/adamw1e-4-vs-adaml23e-5/probe/p}{0.006}
\pndef{e13d/cifar100-20t/er/shared/adamw1e-4-vs-adaml23e-5/probe/wins}{5/5}
\pndef{e13d/cifar100-20t/er/shared/adamw1e-4-vs-adaml25e-4/acc/ci}{[$+$10.2, $+$12.6]}
\pndef{e13d/cifar100-20t/er/shared/adamw1e-4-vs-adaml25e-4/acc/diff}{$+$11.4}
\pndef{e13d/cifar100-20t/er/shared/adamw1e-4-vs-adaml25e-4/acc/hw}{1.2}
\pndef{e13d/cifar100-20t/er/shared/adamw1e-4-vs-adaml25e-4/acc/n}{5}
\pndef{e13d/cifar100-20t/er/shared/adamw1e-4-vs-adaml25e-4/acc/p}{$<$0.001}
\pndef{e13d/cifar100-20t/er/shared/adamw1e-4-vs-adaml25e-4/acc/wins}{5/5}
\pndef{e13d/cifar100-20t/er/shared/adamw1e-4-vs-adaml25e-4/probe/ci}{[$+$6.0, $+$8.1]}
\pndef{e13d/cifar100-20t/er/shared/adamw1e-4-vs-adaml25e-4/probe/diff}{$+$7.0}
\pndef{e13d/cifar100-20t/er/shared/adamw1e-4-vs-adaml25e-4/probe/hw}{1.0}
\pndef{e13d/cifar100-20t/er/shared/adamw1e-4-vs-adaml25e-4/probe/n}{5}
\pndef{e13d/cifar100-20t/er/shared/adamw1e-4-vs-adaml25e-4/probe/p}{$<$0.001}
\pndef{e13d/cifar100-20t/er/shared/adamw1e-4-vs-adaml25e-4/probe/wins}{5/5}
\pndef{e13d/cifar100-20t/er/shared/adamw1e-4-vs-adaml2masked5e-4/acc/ci}{[$+$5.7, $+$7.5]}
\pndef{e13d/cifar100-20t/er/shared/adamw1e-4-vs-adaml2masked5e-4/acc/diff}{$+$6.6}
\pndef{e13d/cifar100-20t/er/shared/adamw1e-4-vs-adaml2masked5e-4/acc/hw}{0.9}
\pndef{e13d/cifar100-20t/er/shared/adamw1e-4-vs-adaml2masked5e-4/acc/n}{5}
\pndef{e13d/cifar100-20t/er/shared/adamw1e-4-vs-adaml2masked5e-4/acc/p}{$<$0.001}
\pndef{e13d/cifar100-20t/er/shared/adamw1e-4-vs-adaml2masked5e-4/acc/wins}{5/5}
\pndef{e13d/cifar100-20t/er/shared/adamw1e-4-vs-adaml2masked5e-4/probe/ci}{[$+$2.9, $+$4.3]}
\pndef{e13d/cifar100-20t/er/shared/adamw1e-4-vs-adaml2masked5e-4/probe/diff}{$+$3.6}
\pndef{e13d/cifar100-20t/er/shared/adamw1e-4-vs-adaml2masked5e-4/probe/hw}{0.7}
\pndef{e13d/cifar100-20t/er/shared/adamw1e-4-vs-adaml2masked5e-4/probe/n}{5}
\pndef{e13d/cifar100-20t/er/shared/adamw1e-4-vs-adaml2masked5e-4/probe/p}{$<$0.001}
\pndef{e13d/cifar100-20t/er/shared/adamw1e-4-vs-adaml2masked5e-4/probe/wins}{5/5}
\pndef{e13d/cifar100-20t/er/shared/adamw1e-4-vs-adamw0.05/acc/ci}{[$-$0.8, $+$0.4]}
\pndef{e13d/cifar100-20t/er/shared/adamw1e-4-vs-adamw0.05/acc/diff}{$-$0.2}
\pndef{e13d/cifar100-20t/er/shared/adamw1e-4-vs-adamw0.05/acc/hw}{0.6}
\pndef{e13d/cifar100-20t/er/shared/adamw1e-4-vs-adamw0.05/acc/n}{5}
\pndef{e13d/cifar100-20t/er/shared/adamw1e-4-vs-adamw0.05/acc/p}{0.389}
\pndef{e13d/cifar100-20t/er/shared/adamw1e-4-vs-adamw0.05/acc/wins}{2/5}
\pndef{e13d/cifar100-20t/er/shared/adamw1e-4-vs-adamw0.05/probe/ci}{[$-$0.9, $+$0.6]}
\pndef{e13d/cifar100-20t/er/shared/adamw1e-4-vs-adamw0.05/probe/diff}{$-$0.2}
\pndef{e13d/cifar100-20t/er/shared/adamw1e-4-vs-adamw0.05/probe/hw}{0.8}
\pndef{e13d/cifar100-20t/er/shared/adamw1e-4-vs-adamw0.05/probe/n}{5}
\pndef{e13d/cifar100-20t/er/shared/adamw1e-4-vs-adamw0.05/probe/p}{0.601}
\pndef{e13d/cifar100-20t/er/shared/adamw1e-4-vs-adamw0.05/probe/wins}{1/5}
\pndef{e13d/cifar100-20t/er/shared/adamw1e-4-vs-adamw0.1/acc/ci}{[$-$0.8, $+$0.6]}
\pndef{e13d/cifar100-20t/er/shared/adamw1e-4-vs-adamw0.1/acc/diff}{$-$0.1}
\pndef{e13d/cifar100-20t/er/shared/adamw1e-4-vs-adamw0.1/acc/hw}{0.7}
\pndef{e13d/cifar100-20t/er/shared/adamw1e-4-vs-adamw0.1/acc/n}{5}
\pndef{e13d/cifar100-20t/er/shared/adamw1e-4-vs-adamw0.1/acc/p}{0.694}
\pndef{e13d/cifar100-20t/er/shared/adamw1e-4-vs-adamw0.1/acc/wins}{2/5}
\pndef{e13d/cifar100-20t/er/shared/adamw1e-4-vs-adamw0.1/probe/ci}{[$-$0.6, $+$0.4]}
\pndef{e13d/cifar100-20t/er/shared/adamw1e-4-vs-adamw0.1/probe/diff}{$-$0.1}
\pndef{e13d/cifar100-20t/er/shared/adamw1e-4-vs-adamw0.1/probe/hw}{0.5}
\pndef{e13d/cifar100-20t/er/shared/adamw1e-4-vs-adamw0.1/probe/n}{5}
\pndef{e13d/cifar100-20t/er/shared/adamw1e-4-vs-adamw0.1/probe/p}{0.649}
\pndef{e13d/cifar100-20t/er/shared/adamw1e-4-vs-adamw0.1/probe/wins}{2/5}
\pndef{e13d/cifar100-20t/er/shared/adamw1e-4-vs-adamw1e-2/acc/ci}{[$-$0.5, $+$1.2]}
\pndef{e13d/cifar100-20t/er/shared/adamw1e-4-vs-adamw1e-2/acc/diff}{$+$0.4}
\pndef{e13d/cifar100-20t/er/shared/adamw1e-4-vs-adamw1e-2/acc/hw}{0.9}
\pndef{e13d/cifar100-20t/er/shared/adamw1e-4-vs-adamw1e-2/acc/n}{5}
\pndef{e13d/cifar100-20t/er/shared/adamw1e-4-vs-adamw1e-2/acc/p}{0.307}
\pndef{e13d/cifar100-20t/er/shared/adamw1e-4-vs-adamw1e-2/acc/wins}{3/5}
\pndef{e13d/cifar100-20t/er/shared/adamw1e-4-vs-adamw1e-2/probe/ci}{[$-$0.3, $+$0.8]}
\pndef{e13d/cifar100-20t/er/shared/adamw1e-4-vs-adamw1e-2/probe/diff}{$+$0.3}
\pndef{e13d/cifar100-20t/er/shared/adamw1e-4-vs-adamw1e-2/probe/hw}{0.5}
\pndef{e13d/cifar100-20t/er/shared/adamw1e-4-vs-adamw1e-2/probe/n}{5}
\pndef{e13d/cifar100-20t/er/shared/adamw1e-4-vs-adamw1e-2/probe/p}{0.239}
\pndef{e13d/cifar100-20t/er/shared/adamw1e-4-vs-adamw1e-2/probe/wins}{4/5}
\pndef{e13d/cifar100-20t/er/shared/adamw1e-4-vs-adamw1e-3/acc/ci}{[$-$0.5, $+$0.6]}
\pndef{e13d/cifar100-20t/er/shared/adamw1e-4-vs-adamw1e-3/acc/diff}{0.0}
\pndef{e13d/cifar100-20t/er/shared/adamw1e-4-vs-adamw1e-3/acc/hw}{0.5}
\pndef{e13d/cifar100-20t/er/shared/adamw1e-4-vs-adamw1e-3/acc/n}{5}
\pndef{e13d/cifar100-20t/er/shared/adamw1e-4-vs-adamw1e-3/acc/p}{0.914}
\pndef{e13d/cifar100-20t/er/shared/adamw1e-4-vs-adamw1e-3/acc/wins}{4/5}
\pndef{e13d/cifar100-20t/er/shared/adamw1e-4-vs-adamw1e-3/probe/ci}{[$-$0.3, $+$0.8]}
\pndef{e13d/cifar100-20t/er/shared/adamw1e-4-vs-adamw1e-3/probe/diff}{$+$0.3}
\pndef{e13d/cifar100-20t/er/shared/adamw1e-4-vs-adamw1e-3/probe/hw}{0.5}
\pndef{e13d/cifar100-20t/er/shared/adamw1e-4-vs-adamw1e-3/probe/n}{5}
\pndef{e13d/cifar100-20t/er/shared/adamw1e-4-vs-adamw1e-3/probe/p}{0.244}
\pndef{e13d/cifar100-20t/er/shared/adamw1e-4-vs-adamw1e-3/probe/wins}{3/5}
\pndef{e13d/cifar100-20t/er/shared/adamw1e-4-vs-sgd1e-4/acc/ci}{[$-$2.2, $-$0.3]}
\pndef{e13d/cifar100-20t/er/shared/adamw1e-4-vs-sgd1e-4/acc/diff}{$-$1.2}
\pndef{e13d/cifar100-20t/er/shared/adamw1e-4-vs-sgd1e-4/acc/hw}{0.9}
\pndef{e13d/cifar100-20t/er/shared/adamw1e-4-vs-sgd1e-4/acc/n}{5}
\pndef{e13d/cifar100-20t/er/shared/adamw1e-4-vs-sgd1e-4/acc/p}{0.024}
\pndef{e13d/cifar100-20t/er/shared/adamw1e-4-vs-sgd1e-4/acc/wins}{0/5}
\pndef{e13d/cifar100-20t/er/shared/adamw1e-4-vs-sgd1e-4/probe/ci}{[0.0, $+$1.2]}
\pndef{e13d/cifar100-20t/er/shared/adamw1e-4-vs-sgd1e-4/probe/diff}{$+$0.6}
\pndef{e13d/cifar100-20t/er/shared/adamw1e-4-vs-sgd1e-4/probe/hw}{0.6}
\pndef{e13d/cifar100-20t/er/shared/adamw1e-4-vs-sgd1e-4/probe/n}{5}
\pndef{e13d/cifar100-20t/er/shared/adamw1e-4-vs-sgd1e-4/probe/p}{0.056}
\pndef{e13d/cifar100-20t/er/shared/adamw1e-4-vs-sgd1e-4/probe/wins}{5/5}
\pndef{e13d/cifar100-20t/ewcl10/shared/adaml21e-4-vs-adam0/acc/ci}{[$-$10.2, $+$6.8]}
\pndef{e13d/cifar100-20t/ewcl10/shared/adaml21e-4-vs-adam0/acc/diff}{$-$1.7}
\pndef{e13d/cifar100-20t/ewcl10/shared/adaml21e-4-vs-adam0/acc/hw}{8.5}
\pndef{e13d/cifar100-20t/ewcl10/shared/adaml21e-4-vs-adam0/acc/n}{3}
\pndef{e13d/cifar100-20t/ewcl10/shared/adaml21e-4-vs-adam0/acc/p}{0.488}
\pndef{e13d/cifar100-20t/ewcl10/shared/adaml21e-4-vs-adam0/acc/wins}{1/3}
\pndef{e13d/cifar100-20t/ewcl10/shared/adaml21e-4-vs-adam0/probe/ci}{[$-$1.6, $+$1.7]}
\pndef{e13d/cifar100-20t/ewcl10/shared/adaml21e-4-vs-adam0/probe/diff}{$+$0.1}
\pndef{e13d/cifar100-20t/ewcl10/shared/adaml21e-4-vs-adam0/probe/hw}{1.6}
\pndef{e13d/cifar100-20t/ewcl10/shared/adaml21e-4-vs-adam0/probe/n}{3}
\pndef{e13d/cifar100-20t/ewcl10/shared/adaml21e-4-vs-adam0/probe/p}{0.842}
\pndef{e13d/cifar100-20t/ewcl10/shared/adaml21e-4-vs-adam0/probe/wins}{1/3}
\pndef{e13d/cifar100-20t/ewcl10/shared/adaml21e-4-vs-adamw0.05/acc/ci}{[$-$7.5, $+$6.0]}
\pndef{e13d/cifar100-20t/ewcl10/shared/adaml21e-4-vs-adamw0.05/acc/diff}{$-$0.7}
\pndef{e13d/cifar100-20t/ewcl10/shared/adaml21e-4-vs-adamw0.05/acc/hw}{6.7}
\pndef{e13d/cifar100-20t/ewcl10/shared/adaml21e-4-vs-adamw0.05/acc/n}{3}
\pndef{e13d/cifar100-20t/ewcl10/shared/adaml21e-4-vs-adamw0.05/acc/p}{0.687}
\pndef{e13d/cifar100-20t/ewcl10/shared/adaml21e-4-vs-adamw0.05/acc/wins}{1/3}
\pndef{e13d/cifar100-20t/ewcl10/shared/adaml21e-4-vs-adamw0.05/probe/ci}{[$-$1.4, $+$1.7]}
\pndef{e13d/cifar100-20t/ewcl10/shared/adaml21e-4-vs-adamw0.05/probe/diff}{$+$0.2}
\pndef{e13d/cifar100-20t/ewcl10/shared/adaml21e-4-vs-adamw0.05/probe/hw}{1.5}
\pndef{e13d/cifar100-20t/ewcl10/shared/adaml21e-4-vs-adamw0.05/probe/n}{3}
\pndef{e13d/cifar100-20t/ewcl10/shared/adaml21e-4-vs-adamw0.05/probe/p}{0.693}
\pndef{e13d/cifar100-20t/ewcl10/shared/adaml21e-4-vs-adamw0.05/probe/wins}{1/3}
\pndef{e13d/cifar100-20t/ewcl10/shared/adamw0.05-vs-adam0/acc/ci}{[$-$10.8, $+$8.9]}
\pndef{e13d/cifar100-20t/ewcl10/shared/adamw0.05-vs-adam0/acc/diff}{$-$0.9}
\pndef{e13d/cifar100-20t/ewcl10/shared/adamw0.05-vs-adam0/acc/hw}{9.9}
\pndef{e13d/cifar100-20t/ewcl10/shared/adamw0.05-vs-adam0/acc/n}{3}
\pndef{e13d/cifar100-20t/ewcl10/shared/adamw0.05-vs-adam0/acc/p}{0.723}
\pndef{e13d/cifar100-20t/ewcl10/shared/adamw0.05-vs-adam0/acc/wins}{1/3}
\pndef{e13d/cifar100-20t/ewcl10/shared/adamw0.05-vs-adam0/probe/ci}{[$-$0.2, 0.0]}
\pndef{e13d/cifar100-20t/ewcl10/shared/adamw0.05-vs-adam0/probe/diff}{$-$0.1}
\pndef{e13d/cifar100-20t/ewcl10/shared/adamw0.05-vs-adam0/probe/hw}{0.1}
\pndef{e13d/cifar100-20t/ewcl10/shared/adamw0.05-vs-adam0/probe/n}{3}
\pndef{e13d/cifar100-20t/ewcl10/shared/adamw0.05-vs-adam0/probe/p}{0.081}
\pndef{e13d/cifar100-20t/ewcl10/shared/adamw0.05-vs-adam0/probe/wins}{0/3}
\pndef{e13d/cifar100-20t/ewcl10/shared/adamw0.05-vs-adaml21e-4/acc/ci}{[$-$6.0, $+$7.5]}
\pndef{e13d/cifar100-20t/ewcl10/shared/adamw0.05-vs-adaml21e-4/acc/diff}{$+$0.7}
\pndef{e13d/cifar100-20t/ewcl10/shared/adamw0.05-vs-adaml21e-4/acc/hw}{6.7}
\pndef{e13d/cifar100-20t/ewcl10/shared/adamw0.05-vs-adaml21e-4/acc/n}{3}
\pndef{e13d/cifar100-20t/ewcl10/shared/adamw0.05-vs-adaml21e-4/acc/p}{0.687}
\pndef{e13d/cifar100-20t/ewcl10/shared/adamw0.05-vs-adaml21e-4/acc/wins}{2/3}
\pndef{e13d/cifar100-20t/ewcl10/shared/adamw0.05-vs-adaml21e-4/probe/ci}{[$-$1.7, $+$1.4]}
\pndef{e13d/cifar100-20t/ewcl10/shared/adamw0.05-vs-adaml21e-4/probe/diff}{$-$0.2}
\pndef{e13d/cifar100-20t/ewcl10/shared/adamw0.05-vs-adaml21e-4/probe/hw}{1.5}
\pndef{e13d/cifar100-20t/ewcl10/shared/adamw0.05-vs-adaml21e-4/probe/n}{3}
\pndef{e13d/cifar100-20t/ewcl10/shared/adamw0.05-vs-adaml21e-4/probe/p}{0.693}
\pndef{e13d/cifar100-20t/ewcl10/shared/adamw0.05-vs-adaml21e-4/probe/wins}{2/3}
\pndef{e13d/cifar100-20t/ewcl100/shared/adaml21e-4-vs-adam0/acc/ci}{[$-$7.2, $-$2.5]}
\pndef{e13d/cifar100-20t/ewcl100/shared/adaml21e-4-vs-adam0/acc/diff}{$-$4.9}
\pndef{e13d/cifar100-20t/ewcl100/shared/adaml21e-4-vs-adam0/acc/hw}{2.3}
\pndef{e13d/cifar100-20t/ewcl100/shared/adaml21e-4-vs-adam0/acc/n}{5}
\pndef{e13d/cifar100-20t/ewcl100/shared/adaml21e-4-vs-adam0/acc/p}{0.004}
\pndef{e13d/cifar100-20t/ewcl100/shared/adaml21e-4-vs-adam0/acc/wins}{0/5}
\pndef{e13d/cifar100-20t/ewcl100/shared/adaml21e-4-vs-adam0/probe/ci}{[$-$0.1, $+$1.0]}
\pndef{e13d/cifar100-20t/ewcl100/shared/adaml21e-4-vs-adam0/probe/diff}{$+$0.5}
\pndef{e13d/cifar100-20t/ewcl100/shared/adaml21e-4-vs-adam0/probe/hw}{0.5}
\pndef{e13d/cifar100-20t/ewcl100/shared/adaml21e-4-vs-adam0/probe/n}{5}
\pndef{e13d/cifar100-20t/ewcl100/shared/adaml21e-4-vs-adam0/probe/p}{0.070}
\pndef{e13d/cifar100-20t/ewcl100/shared/adaml21e-4-vs-adam0/probe/wins}{4/5}
\pndef{e13d/cifar100-20t/ewcl100/shared/adaml21e-4-vs-adaml25e-4/acc/ci}{[$+$1.0, $+$5.0]}
\pndef{e13d/cifar100-20t/ewcl100/shared/adaml21e-4-vs-adaml25e-4/acc/diff}{$+$3.0}
\pndef{e13d/cifar100-20t/ewcl100/shared/adaml21e-4-vs-adaml25e-4/acc/hw}{2.0}
\pndef{e13d/cifar100-20t/ewcl100/shared/adaml21e-4-vs-adaml25e-4/acc/n}{5}
\pndef{e13d/cifar100-20t/ewcl100/shared/adaml21e-4-vs-adaml25e-4/acc/p}{0.015}
\pndef{e13d/cifar100-20t/ewcl100/shared/adaml21e-4-vs-adaml25e-4/acc/wins}{5/5}
\pndef{e13d/cifar100-20t/ewcl100/shared/adaml21e-4-vs-adaml25e-4/probe/ci}{[0.0, $+$0.7]}
\pndef{e13d/cifar100-20t/ewcl100/shared/adaml21e-4-vs-adaml25e-4/probe/diff}{$+$0.4}
\pndef{e13d/cifar100-20t/ewcl100/shared/adaml21e-4-vs-adaml25e-4/probe/hw}{0.4}
\pndef{e13d/cifar100-20t/ewcl100/shared/adaml21e-4-vs-adaml25e-4/probe/n}{5}
\pndef{e13d/cifar100-20t/ewcl100/shared/adaml21e-4-vs-adaml25e-4/probe/p}{0.046}
\pndef{e13d/cifar100-20t/ewcl100/shared/adaml21e-4-vs-adaml25e-4/probe/wins}{4/5}
\pndef{e13d/cifar100-20t/ewcl100/shared/adaml21e-4-vs-adamw0.05/acc/ci}{[$-$7.3, $-$3.5]}
\pndef{e13d/cifar100-20t/ewcl100/shared/adaml21e-4-vs-adamw0.05/acc/diff}{$-$5.4}
\pndef{e13d/cifar100-20t/ewcl100/shared/adaml21e-4-vs-adamw0.05/acc/hw}{1.9}
\pndef{e13d/cifar100-20t/ewcl100/shared/adaml21e-4-vs-adamw0.05/acc/n}{5}
\pndef{e13d/cifar100-20t/ewcl100/shared/adaml21e-4-vs-adamw0.05/acc/p}{0.001}
\pndef{e13d/cifar100-20t/ewcl100/shared/adaml21e-4-vs-adamw0.05/acc/wins}{0/5}
\pndef{e13d/cifar100-20t/ewcl100/shared/adaml21e-4-vs-adamw0.05/probe/ci}{[$-$0.6, $+$0.6]}
\pndef{e13d/cifar100-20t/ewcl100/shared/adaml21e-4-vs-adamw0.05/probe/diff}{0.0}
\pndef{e13d/cifar100-20t/ewcl100/shared/adaml21e-4-vs-adamw0.05/probe/hw}{0.6}
\pndef{e13d/cifar100-20t/ewcl100/shared/adaml21e-4-vs-adamw0.05/probe/n}{5}
\pndef{e13d/cifar100-20t/ewcl100/shared/adaml21e-4-vs-adamw0.05/probe/p}{0.880}
\pndef{e13d/cifar100-20t/ewcl100/shared/adaml21e-4-vs-adamw0.05/probe/wins}{3/5}
\pndef{e13d/cifar100-20t/ewcl100/shared/adaml21e-4-vs-sgd1e-4/acc/ci}{[$-$3.0, $+$0.8]}
\pndef{e13d/cifar100-20t/ewcl100/shared/adaml21e-4-vs-sgd1e-4/acc/diff}{$-$1.1}
\pndef{e13d/cifar100-20t/ewcl100/shared/adaml21e-4-vs-sgd1e-4/acc/hw}{1.9}
\pndef{e13d/cifar100-20t/ewcl100/shared/adaml21e-4-vs-sgd1e-4/acc/n}{5}
\pndef{e13d/cifar100-20t/ewcl100/shared/adaml21e-4-vs-sgd1e-4/acc/p}{0.188}
\pndef{e13d/cifar100-20t/ewcl100/shared/adaml21e-4-vs-sgd1e-4/acc/wins}{1/5}
\pndef{e13d/cifar100-20t/ewcl100/shared/adaml21e-4-vs-sgd1e-4/probe/ci}{[$+$10.2, $+$12.1]}
\pndef{e13d/cifar100-20t/ewcl100/shared/adaml21e-4-vs-sgd1e-4/probe/diff}{$+$11.2}
\pndef{e13d/cifar100-20t/ewcl100/shared/adaml21e-4-vs-sgd1e-4/probe/hw}{0.9}
\pndef{e13d/cifar100-20t/ewcl100/shared/adaml21e-4-vs-sgd1e-4/probe/n}{5}
\pndef{e13d/cifar100-20t/ewcl100/shared/adaml21e-4-vs-sgd1e-4/probe/p}{$<$0.001}
\pndef{e13d/cifar100-20t/ewcl100/shared/adaml21e-4-vs-sgd1e-4/probe/wins}{5/5}
\pndef{e13d/cifar100-20t/ewcl100/shared/adaml25e-4-vs-adam0/acc/ci}{[$-$9.9, $-$5.7]}
\pndef{e13d/cifar100-20t/ewcl100/shared/adaml25e-4-vs-adam0/acc/diff}{$-$7.8}
\pndef{e13d/cifar100-20t/ewcl100/shared/adaml25e-4-vs-adam0/acc/hw}{2.1}
\pndef{e13d/cifar100-20t/ewcl100/shared/adaml25e-4-vs-adam0/acc/n}{5}
\pndef{e13d/cifar100-20t/ewcl100/shared/adaml25e-4-vs-adam0/acc/p}{$<$0.001}
\pndef{e13d/cifar100-20t/ewcl100/shared/adaml25e-4-vs-adam0/acc/wins}{0/5}
\pndef{e13d/cifar100-20t/ewcl100/shared/adaml25e-4-vs-adam0/probe/ci}{[$-$0.3, $+$0.5]}
\pndef{e13d/cifar100-20t/ewcl100/shared/adaml25e-4-vs-adam0/probe/diff}{$+$0.1}
\pndef{e13d/cifar100-20t/ewcl100/shared/adaml25e-4-vs-adam0/probe/hw}{0.4}
\pndef{e13d/cifar100-20t/ewcl100/shared/adaml25e-4-vs-adam0/probe/n}{5}
\pndef{e13d/cifar100-20t/ewcl100/shared/adaml25e-4-vs-adam0/probe/p}{0.459}
\pndef{e13d/cifar100-20t/ewcl100/shared/adaml25e-4-vs-adam0/probe/wins}{3/5}
\pndef{e13d/cifar100-20t/ewcl100/shared/adaml25e-4-vs-adaml21e-4/acc/ci}{[$-$5.0, $-$1.0]}
\pndef{e13d/cifar100-20t/ewcl100/shared/adaml25e-4-vs-adaml21e-4/acc/diff}{$-$3.0}
\pndef{e13d/cifar100-20t/ewcl100/shared/adaml25e-4-vs-adaml21e-4/acc/hw}{2.0}
\pndef{e13d/cifar100-20t/ewcl100/shared/adaml25e-4-vs-adaml21e-4/acc/n}{5}
\pndef{e13d/cifar100-20t/ewcl100/shared/adaml25e-4-vs-adaml21e-4/acc/p}{0.015}
\pndef{e13d/cifar100-20t/ewcl100/shared/adaml25e-4-vs-adaml21e-4/acc/wins}{0/5}
\pndef{e13d/cifar100-20t/ewcl100/shared/adaml25e-4-vs-adaml21e-4/probe/ci}{[$-$0.7, 0.0]}
\pndef{e13d/cifar100-20t/ewcl100/shared/adaml25e-4-vs-adaml21e-4/probe/diff}{$-$0.4}
\pndef{e13d/cifar100-20t/ewcl100/shared/adaml25e-4-vs-adaml21e-4/probe/hw}{0.4}
\pndef{e13d/cifar100-20t/ewcl100/shared/adaml25e-4-vs-adaml21e-4/probe/n}{5}
\pndef{e13d/cifar100-20t/ewcl100/shared/adaml25e-4-vs-adaml21e-4/probe/p}{0.046}
\pndef{e13d/cifar100-20t/ewcl100/shared/adaml25e-4-vs-adaml21e-4/probe/wins}{1/5}
\pndef{e13d/cifar100-20t/ewcl100/shared/adaml25e-4-vs-adamw0.05/acc/ci}{[$-$9.9, $-$6.8]}
\pndef{e13d/cifar100-20t/ewcl100/shared/adaml25e-4-vs-adamw0.05/acc/diff}{$-$8.3}
\pndef{e13d/cifar100-20t/ewcl100/shared/adaml25e-4-vs-adamw0.05/acc/hw}{1.5}
\pndef{e13d/cifar100-20t/ewcl100/shared/adaml25e-4-vs-adamw0.05/acc/n}{5}
\pndef{e13d/cifar100-20t/ewcl100/shared/adaml25e-4-vs-adamw0.05/acc/p}{$<$0.001}
\pndef{e13d/cifar100-20t/ewcl100/shared/adaml25e-4-vs-adamw0.05/acc/wins}{0/5}
\pndef{e13d/cifar100-20t/ewcl100/shared/adaml25e-4-vs-adamw0.05/probe/ci}{[$-$0.7, 0.0]}
\pndef{e13d/cifar100-20t/ewcl100/shared/adaml25e-4-vs-adamw0.05/probe/diff}{$-$0.3}
\pndef{e13d/cifar100-20t/ewcl100/shared/adaml25e-4-vs-adamw0.05/probe/hw}{0.3}
\pndef{e13d/cifar100-20t/ewcl100/shared/adaml25e-4-vs-adamw0.05/probe/n}{5}
\pndef{e13d/cifar100-20t/ewcl100/shared/adaml25e-4-vs-adamw0.05/probe/p}{0.050}
\pndef{e13d/cifar100-20t/ewcl100/shared/adaml25e-4-vs-adamw0.05/probe/wins}{1/5}
\pndef{e13d/cifar100-20t/ewcl100/shared/adaml25e-4-vs-sgd1e-4/acc/ci}{[$-$6.5, $-$1.6]}
\pndef{e13d/cifar100-20t/ewcl100/shared/adaml25e-4-vs-sgd1e-4/acc/diff}{$-$4.0}
\pndef{e13d/cifar100-20t/ewcl100/shared/adaml25e-4-vs-sgd1e-4/acc/hw}{2.4}
\pndef{e13d/cifar100-20t/ewcl100/shared/adaml25e-4-vs-sgd1e-4/acc/n}{5}
\pndef{e13d/cifar100-20t/ewcl100/shared/adaml25e-4-vs-sgd1e-4/acc/p}{0.010}
\pndef{e13d/cifar100-20t/ewcl100/shared/adaml25e-4-vs-sgd1e-4/acc/wins}{0/5}
\pndef{e13d/cifar100-20t/ewcl100/shared/adaml25e-4-vs-sgd1e-4/probe/ci}{[$+$9.7, $+$11.9]}
\pndef{e13d/cifar100-20t/ewcl100/shared/adaml25e-4-vs-sgd1e-4/probe/diff}{$+$10.8}
\pndef{e13d/cifar100-20t/ewcl100/shared/adaml25e-4-vs-sgd1e-4/probe/hw}{1.1}
\pndef{e13d/cifar100-20t/ewcl100/shared/adaml25e-4-vs-sgd1e-4/probe/n}{5}
\pndef{e13d/cifar100-20t/ewcl100/shared/adaml25e-4-vs-sgd1e-4/probe/p}{$<$0.001}
\pndef{e13d/cifar100-20t/ewcl100/shared/adaml25e-4-vs-sgd1e-4/probe/wins}{5/5}
\pndef{e13d/cifar100-20t/ewcl100/shared/adamw0.05-vs-adam0/acc/ci}{[$-$0.4, $+$1.5]}
\pndef{e13d/cifar100-20t/ewcl100/shared/adamw0.05-vs-adam0/acc/diff}{$+$0.5}
\pndef{e13d/cifar100-20t/ewcl100/shared/adamw0.05-vs-adam0/acc/hw}{1.0}
\pndef{e13d/cifar100-20t/ewcl100/shared/adamw0.05-vs-adam0/acc/n}{5}
\pndef{e13d/cifar100-20t/ewcl100/shared/adamw0.05-vs-adam0/acc/p}{0.209}
\pndef{e13d/cifar100-20t/ewcl100/shared/adamw0.05-vs-adam0/acc/wins}{4/5}
\pndef{e13d/cifar100-20t/ewcl100/shared/adamw0.05-vs-adam0/probe/ci}{[$-$0.2, $+$1.1]}
\pndef{e13d/cifar100-20t/ewcl100/shared/adamw0.05-vs-adam0/probe/diff}{$+$0.4}
\pndef{e13d/cifar100-20t/ewcl100/shared/adamw0.05-vs-adam0/probe/hw}{0.7}
\pndef{e13d/cifar100-20t/ewcl100/shared/adamw0.05-vs-adam0/probe/n}{5}
\pndef{e13d/cifar100-20t/ewcl100/shared/adamw0.05-vs-adam0/probe/p}{0.134}
\pndef{e13d/cifar100-20t/ewcl100/shared/adamw0.05-vs-adam0/probe/wins}{4/5}
\pndef{e13d/cifar100-20t/ewcl100/shared/adamw0.05-vs-adaml21e-4/acc/ci}{[$+$3.5, $+$7.3]}
\pndef{e13d/cifar100-20t/ewcl100/shared/adamw0.05-vs-adaml21e-4/acc/diff}{$+$5.4}
\pndef{e13d/cifar100-20t/ewcl100/shared/adamw0.05-vs-adaml21e-4/acc/hw}{1.9}
\pndef{e13d/cifar100-20t/ewcl100/shared/adamw0.05-vs-adaml21e-4/acc/n}{5}
\pndef{e13d/cifar100-20t/ewcl100/shared/adamw0.05-vs-adaml21e-4/acc/p}{0.001}
\pndef{e13d/cifar100-20t/ewcl100/shared/adamw0.05-vs-adaml21e-4/acc/wins}{5/5}
\pndef{e13d/cifar100-20t/ewcl100/shared/adamw0.05-vs-adaml21e-4/probe/ci}{[$-$0.6, $+$0.6]}
\pndef{e13d/cifar100-20t/ewcl100/shared/adamw0.05-vs-adaml21e-4/probe/diff}{0.0}
\pndef{e13d/cifar100-20t/ewcl100/shared/adamw0.05-vs-adaml21e-4/probe/hw}{0.6}
\pndef{e13d/cifar100-20t/ewcl100/shared/adamw0.05-vs-adaml21e-4/probe/n}{5}
\pndef{e13d/cifar100-20t/ewcl100/shared/adamw0.05-vs-adaml21e-4/probe/p}{0.880}
\pndef{e13d/cifar100-20t/ewcl100/shared/adamw0.05-vs-adaml21e-4/probe/wins}{2/5}
\pndef{e13d/cifar100-20t/ewcl100/shared/adamw0.05-vs-adaml25e-4/acc/ci}{[$+$6.8, $+$9.9]}
\pndef{e13d/cifar100-20t/ewcl100/shared/adamw0.05-vs-adaml25e-4/acc/diff}{$+$8.3}
\pndef{e13d/cifar100-20t/ewcl100/shared/adamw0.05-vs-adaml25e-4/acc/hw}{1.5}
\pndef{e13d/cifar100-20t/ewcl100/shared/adamw0.05-vs-adaml25e-4/acc/n}{5}
\pndef{e13d/cifar100-20t/ewcl100/shared/adamw0.05-vs-adaml25e-4/acc/p}{$<$0.001}
\pndef{e13d/cifar100-20t/ewcl100/shared/adamw0.05-vs-adaml25e-4/acc/wins}{5/5}
\pndef{e13d/cifar100-20t/ewcl100/shared/adamw0.05-vs-adaml25e-4/probe/ci}{[0.0, $+$0.7]}
\pndef{e13d/cifar100-20t/ewcl100/shared/adamw0.05-vs-adaml25e-4/probe/diff}{$+$0.3}
\pndef{e13d/cifar100-20t/ewcl100/shared/adamw0.05-vs-adaml25e-4/probe/hw}{0.3}
\pndef{e13d/cifar100-20t/ewcl100/shared/adamw0.05-vs-adaml25e-4/probe/n}{5}
\pndef{e13d/cifar100-20t/ewcl100/shared/adamw0.05-vs-adaml25e-4/probe/p}{0.050}
\pndef{e13d/cifar100-20t/ewcl100/shared/adamw0.05-vs-adaml25e-4/probe/wins}{4/5}
\pndef{e13d/cifar100-20t/ewcl100/shared/adamw0.05-vs-sgd1e-4/acc/ci}{[$+$2.9, $+$5.7]}
\pndef{e13d/cifar100-20t/ewcl100/shared/adamw0.05-vs-sgd1e-4/acc/diff}{$+$4.3}
\pndef{e13d/cifar100-20t/ewcl100/shared/adamw0.05-vs-sgd1e-4/acc/hw}{1.4}
\pndef{e13d/cifar100-20t/ewcl100/shared/adamw0.05-vs-sgd1e-4/acc/n}{5}
\pndef{e13d/cifar100-20t/ewcl100/shared/adamw0.05-vs-sgd1e-4/acc/p}{$<$0.001}
\pndef{e13d/cifar100-20t/ewcl100/shared/adamw0.05-vs-sgd1e-4/acc/wins}{5/5}
\pndef{e13d/cifar100-20t/ewcl100/shared/adamw0.05-vs-sgd1e-4/probe/ci}{[$+$9.9, $+$12.3]}
\pndef{e13d/cifar100-20t/ewcl100/shared/adamw0.05-vs-sgd1e-4/probe/diff}{$+$11.1}
\pndef{e13d/cifar100-20t/ewcl100/shared/adamw0.05-vs-sgd1e-4/probe/hw}{1.2}
\pndef{e13d/cifar100-20t/ewcl100/shared/adamw0.05-vs-sgd1e-4/probe/n}{5}
\pndef{e13d/cifar100-20t/ewcl100/shared/adamw0.05-vs-sgd1e-4/probe/p}{$<$0.001}
\pndef{e13d/cifar100-20t/ewcl100/shared/adamw0.05-vs-sgd1e-4/probe/wins}{5/5}
\pndef{e13d/cifar100-20t/ewcl1000/shared/adaml21e-4-vs-adam0/acc/ci}{[$-$1.2, $+$1.3]}
\pndef{e13d/cifar100-20t/ewcl1000/shared/adaml21e-4-vs-adam0/acc/diff}{0.0}
\pndef{e13d/cifar100-20t/ewcl1000/shared/adaml21e-4-vs-adam0/acc/hw}{1.3}
\pndef{e13d/cifar100-20t/ewcl1000/shared/adaml21e-4-vs-adam0/acc/n}{3}
\pndef{e13d/cifar100-20t/ewcl1000/shared/adaml21e-4-vs-adam0/acc/p}{0.913}
\pndef{e13d/cifar100-20t/ewcl1000/shared/adaml21e-4-vs-adam0/acc/wins}{1/3}
\pndef{e13d/cifar100-20t/ewcl1000/shared/adaml21e-4-vs-adam0/probe/ci}{[$-$1.7, $+$2.7]}
\pndef{e13d/cifar100-20t/ewcl1000/shared/adaml21e-4-vs-adam0/probe/diff}{$+$0.5}
\pndef{e13d/cifar100-20t/ewcl1000/shared/adaml21e-4-vs-adam0/probe/hw}{2.2}
\pndef{e13d/cifar100-20t/ewcl1000/shared/adaml21e-4-vs-adam0/probe/n}{3}
\pndef{e13d/cifar100-20t/ewcl1000/shared/adaml21e-4-vs-adam0/probe/p}{0.459}
\pndef{e13d/cifar100-20t/ewcl1000/shared/adaml21e-4-vs-adam0/probe/wins}{2/3}
\pndef{e13d/cifar100-20t/ewcl1000/shared/adaml21e-4-vs-adamw0.05/acc/ci}{[$-$1.6, $+$0.8]}
\pndef{e13d/cifar100-20t/ewcl1000/shared/adaml21e-4-vs-adamw0.05/acc/diff}{$-$0.4}
\pndef{e13d/cifar100-20t/ewcl1000/shared/adaml21e-4-vs-adamw0.05/acc/hw}{1.2}
\pndef{e13d/cifar100-20t/ewcl1000/shared/adaml21e-4-vs-adamw0.05/acc/n}{3}
\pndef{e13d/cifar100-20t/ewcl1000/shared/adaml21e-4-vs-adamw0.05/acc/p}{0.273}
\pndef{e13d/cifar100-20t/ewcl1000/shared/adaml21e-4-vs-adamw0.05/acc/wins}{0/3}
\pndef{e13d/cifar100-20t/ewcl1000/shared/adaml21e-4-vs-adamw0.05/probe/ci}{[$-$0.8, $+$2.0]}
\pndef{e13d/cifar100-20t/ewcl1000/shared/adaml21e-4-vs-adamw0.05/probe/diff}{$+$0.6}
\pndef{e13d/cifar100-20t/ewcl1000/shared/adaml21e-4-vs-adamw0.05/probe/hw}{1.4}
\pndef{e13d/cifar100-20t/ewcl1000/shared/adaml21e-4-vs-adamw0.05/probe/n}{3}
\pndef{e13d/cifar100-20t/ewcl1000/shared/adaml21e-4-vs-adamw0.05/probe/p}{0.214}
\pndef{e13d/cifar100-20t/ewcl1000/shared/adaml21e-4-vs-adamw0.05/probe/wins}{2/3}
\pndef{e13d/cifar100-20t/ewcl1000/shared/adamw0.05-vs-adam0/acc/ci}{[$-$0.7, $+$1.5]}
\pndef{e13d/cifar100-20t/ewcl1000/shared/adamw0.05-vs-adam0/acc/diff}{$+$0.4}
\pndef{e13d/cifar100-20t/ewcl1000/shared/adamw0.05-vs-adam0/acc/hw}{1.1}
\pndef{e13d/cifar100-20t/ewcl1000/shared/adamw0.05-vs-adam0/acc/n}{3}
\pndef{e13d/cifar100-20t/ewcl1000/shared/adamw0.05-vs-adam0/acc/p}{0.227}
\pndef{e13d/cifar100-20t/ewcl1000/shared/adamw0.05-vs-adam0/acc/wins}{2/3}
\pndef{e13d/cifar100-20t/ewcl1000/shared/adamw0.05-vs-adam0/probe/ci}{[$-$1.2, $+$1.0]}
\pndef{e13d/cifar100-20t/ewcl1000/shared/adamw0.05-vs-adam0/probe/diff}{$-$0.1}
\pndef{e13d/cifar100-20t/ewcl1000/shared/adamw0.05-vs-adam0/probe/hw}{1.1}
\pndef{e13d/cifar100-20t/ewcl1000/shared/adamw0.05-vs-adam0/probe/n}{3}
\pndef{e13d/cifar100-20t/ewcl1000/shared/adamw0.05-vs-adam0/probe/p}{0.650}
\pndef{e13d/cifar100-20t/ewcl1000/shared/adamw0.05-vs-adam0/probe/wins}{1/3}
\pndef{e13d/cifar100-20t/ewcl1000/shared/adamw0.05-vs-adaml21e-4/acc/ci}{[$-$0.8, $+$1.6]}
\pndef{e13d/cifar100-20t/ewcl1000/shared/adamw0.05-vs-adaml21e-4/acc/diff}{$+$0.4}
\pndef{e13d/cifar100-20t/ewcl1000/shared/adamw0.05-vs-adaml21e-4/acc/hw}{1.2}
\pndef{e13d/cifar100-20t/ewcl1000/shared/adamw0.05-vs-adaml21e-4/acc/n}{3}
\pndef{e13d/cifar100-20t/ewcl1000/shared/adamw0.05-vs-adaml21e-4/acc/p}{0.273}
\pndef{e13d/cifar100-20t/ewcl1000/shared/adamw0.05-vs-adaml21e-4/acc/wins}{3/3}
\pndef{e13d/cifar100-20t/ewcl1000/shared/adamw0.05-vs-adaml21e-4/probe/ci}{[$-$2.0, $+$0.8]}
\pndef{e13d/cifar100-20t/ewcl1000/shared/adamw0.05-vs-adaml21e-4/probe/diff}{$-$0.6}
\pndef{e13d/cifar100-20t/ewcl1000/shared/adamw0.05-vs-adaml21e-4/probe/hw}{1.4}
\pndef{e13d/cifar100-20t/ewcl1000/shared/adamw0.05-vs-adaml21e-4/probe/n}{3}
\pndef{e13d/cifar100-20t/ewcl1000/shared/adamw0.05-vs-adaml21e-4/probe/p}{0.214}
\pndef{e13d/cifar100-20t/ewcl1000/shared/adamw0.05-vs-adaml21e-4/probe/wins}{1/3}
\pndef{e13d/cifar100-20t/ewcl30/shared/adaml21e-4-vs-adam0/acc/ci}{[$-$10.0, $-$1.0]}
\pndef{e13d/cifar100-20t/ewcl30/shared/adaml21e-4-vs-adam0/acc/diff}{$-$5.5}
\pndef{e13d/cifar100-20t/ewcl30/shared/adaml21e-4-vs-adam0/acc/hw}{4.5}
\pndef{e13d/cifar100-20t/ewcl30/shared/adaml21e-4-vs-adam0/acc/n}{3}
\pndef{e13d/cifar100-20t/ewcl30/shared/adaml21e-4-vs-adam0/acc/p}{0.034}
\pndef{e13d/cifar100-20t/ewcl30/shared/adaml21e-4-vs-adam0/acc/wins}{0/3}
\pndef{e13d/cifar100-20t/ewcl30/shared/adaml21e-4-vs-adam0/probe/ci}{[$-$2.0, $+$1.1]}
\pndef{e13d/cifar100-20t/ewcl30/shared/adaml21e-4-vs-adam0/probe/diff}{$-$0.4}
\pndef{e13d/cifar100-20t/ewcl30/shared/adaml21e-4-vs-adam0/probe/hw}{1.5}
\pndef{e13d/cifar100-20t/ewcl30/shared/adaml21e-4-vs-adam0/probe/n}{3}
\pndef{e13d/cifar100-20t/ewcl30/shared/adaml21e-4-vs-adam0/probe/p}{0.342}
\pndef{e13d/cifar100-20t/ewcl30/shared/adaml21e-4-vs-adam0/probe/wins}{1/3}
\pndef{e13d/cifar100-20t/ewcl30/shared/adaml21e-4-vs-adamw0.05/acc/ci}{[$-$7.6, $-$0.2]}
\pndef{e13d/cifar100-20t/ewcl30/shared/adaml21e-4-vs-adamw0.05/acc/diff}{$-$3.9}
\pndef{e13d/cifar100-20t/ewcl30/shared/adaml21e-4-vs-adamw0.05/acc/hw}{3.7}
\pndef{e13d/cifar100-20t/ewcl30/shared/adaml21e-4-vs-adamw0.05/acc/n}{3}
\pndef{e13d/cifar100-20t/ewcl30/shared/adaml21e-4-vs-adamw0.05/acc/p}{0.044}
\pndef{e13d/cifar100-20t/ewcl30/shared/adaml21e-4-vs-adamw0.05/acc/wins}{0/3}
\pndef{e13d/cifar100-20t/ewcl30/shared/adaml21e-4-vs-adamw0.05/probe/ci}{[$-$1.7, $+$1.0]}
\pndef{e13d/cifar100-20t/ewcl30/shared/adaml21e-4-vs-adamw0.05/probe/diff}{$-$0.3}
\pndef{e13d/cifar100-20t/ewcl30/shared/adaml21e-4-vs-adamw0.05/probe/hw}{1.3}
\pndef{e13d/cifar100-20t/ewcl30/shared/adaml21e-4-vs-adamw0.05/probe/n}{3}
\pndef{e13d/cifar100-20t/ewcl30/shared/adaml21e-4-vs-adamw0.05/probe/p}{0.399}
\pndef{e13d/cifar100-20t/ewcl30/shared/adaml21e-4-vs-adamw0.05/probe/wins}{1/3}
\pndef{e13d/cifar100-20t/ewcl30/shared/adamw0.05-vs-adam0/acc/ci}{[$-$5.4, $+$2.2]}
\pndef{e13d/cifar100-20t/ewcl30/shared/adamw0.05-vs-adam0/acc/diff}{$-$1.6}
\pndef{e13d/cifar100-20t/ewcl30/shared/adamw0.05-vs-adam0/acc/hw}{3.8}
\pndef{e13d/cifar100-20t/ewcl30/shared/adamw0.05-vs-adam0/acc/n}{3}
\pndef{e13d/cifar100-20t/ewcl30/shared/adamw0.05-vs-adam0/acc/p}{0.214}
\pndef{e13d/cifar100-20t/ewcl30/shared/adamw0.05-vs-adam0/acc/wins}{0/3}
\pndef{e13d/cifar100-20t/ewcl30/shared/adamw0.05-vs-adam0/probe/ci}{[$-$0.3, $+$0.1]}
\pndef{e13d/cifar100-20t/ewcl30/shared/adamw0.05-vs-adam0/probe/diff}{$-$0.1}
\pndef{e13d/cifar100-20t/ewcl30/shared/adamw0.05-vs-adam0/probe/hw}{0.2}
\pndef{e13d/cifar100-20t/ewcl30/shared/adamw0.05-vs-adam0/probe/n}{3}
\pndef{e13d/cifar100-20t/ewcl30/shared/adamw0.05-vs-adam0/probe/p}{0.137}
\pndef{e13d/cifar100-20t/ewcl30/shared/adamw0.05-vs-adam0/probe/wins}{0/3}
\pndef{e13d/cifar100-20t/ewcl30/shared/adamw0.05-vs-adaml21e-4/acc/ci}{[$+$0.2, $+$7.6]}
\pndef{e13d/cifar100-20t/ewcl30/shared/adamw0.05-vs-adaml21e-4/acc/diff}{$+$3.9}
\pndef{e13d/cifar100-20t/ewcl30/shared/adamw0.05-vs-adaml21e-4/acc/hw}{3.7}
\pndef{e13d/cifar100-20t/ewcl30/shared/adamw0.05-vs-adaml21e-4/acc/n}{3}
\pndef{e13d/cifar100-20t/ewcl30/shared/adamw0.05-vs-adaml21e-4/acc/p}{0.044}
\pndef{e13d/cifar100-20t/ewcl30/shared/adamw0.05-vs-adaml21e-4/acc/wins}{3/3}
\pndef{e13d/cifar100-20t/ewcl30/shared/adamw0.05-vs-adaml21e-4/probe/ci}{[$-$1.0, $+$1.7]}
\pndef{e13d/cifar100-20t/ewcl30/shared/adamw0.05-vs-adaml21e-4/probe/diff}{$+$0.3}
\pndef{e13d/cifar100-20t/ewcl30/shared/adamw0.05-vs-adaml21e-4/probe/hw}{1.3}
\pndef{e13d/cifar100-20t/ewcl30/shared/adamw0.05-vs-adaml21e-4/probe/n}{3}
\pndef{e13d/cifar100-20t/ewcl30/shared/adamw0.05-vs-adaml21e-4/probe/p}{0.399}
\pndef{e13d/cifar100-20t/ewcl30/shared/adamw0.05-vs-adaml21e-4/probe/wins}{2/3}
\pndef{e13d/cifar100-20t/lwf/separate/adaml21e-4-vs-adam0/acc/ci}{[$-$19.6, $-$13.7]}
\pndef{e13d/cifar100-20t/lwf/separate/adaml21e-4-vs-adam0/acc/diff}{$-$16.7}
\pndef{e13d/cifar100-20t/lwf/separate/adaml21e-4-vs-adam0/acc/hw}{3.0}
\pndef{e13d/cifar100-20t/lwf/separate/adaml21e-4-vs-adam0/acc/n}{5}
\pndef{e13d/cifar100-20t/lwf/separate/adaml21e-4-vs-adam0/acc/p}{$<$0.001}
\pndef{e13d/cifar100-20t/lwf/separate/adaml21e-4-vs-adam0/acc/wins}{0/5}
\pndef{e13d/cifar100-20t/lwf/separate/adaml21e-4-vs-adam0/probe/ci}{[$-$4.4, $-$2.4]}
\pndef{e13d/cifar100-20t/lwf/separate/adaml21e-4-vs-adam0/probe/diff}{$-$3.4}
\pndef{e13d/cifar100-20t/lwf/separate/adaml21e-4-vs-adam0/probe/hw}{1.0}
\pndef{e13d/cifar100-20t/lwf/separate/adaml21e-4-vs-adam0/probe/n}{5}
\pndef{e13d/cifar100-20t/lwf/separate/adaml21e-4-vs-adam0/probe/p}{$<$0.001}
\pndef{e13d/cifar100-20t/lwf/separate/adaml21e-4-vs-adam0/probe/wins}{0/5}
\pndef{e13d/cifar100-20t/lwf/separate/adaml21e-4-vs-adaml25e-4/acc/ci}{[$+$24.7, $+$29.9]}
\pndef{e13d/cifar100-20t/lwf/separate/adaml21e-4-vs-adaml25e-4/acc/diff}{$+$27.3}
\pndef{e13d/cifar100-20t/lwf/separate/adaml21e-4-vs-adaml25e-4/acc/hw}{2.6}
\pndef{e13d/cifar100-20t/lwf/separate/adaml21e-4-vs-adaml25e-4/acc/n}{5}
\pndef{e13d/cifar100-20t/lwf/separate/adaml21e-4-vs-adaml25e-4/acc/p}{$<$0.001}
\pndef{e13d/cifar100-20t/lwf/separate/adaml21e-4-vs-adaml25e-4/acc/wins}{5/5}
\pndef{e13d/cifar100-20t/lwf/separate/adaml21e-4-vs-adaml25e-4/probe/ci}{[$+$10.4, $+$17.6]}
\pndef{e13d/cifar100-20t/lwf/separate/adaml21e-4-vs-adaml25e-4/probe/diff}{$+$14.0}
\pndef{e13d/cifar100-20t/lwf/separate/adaml21e-4-vs-adaml25e-4/probe/hw}{3.6}
\pndef{e13d/cifar100-20t/lwf/separate/adaml21e-4-vs-adaml25e-4/probe/n}{5}
\pndef{e13d/cifar100-20t/lwf/separate/adaml21e-4-vs-adaml25e-4/probe/p}{$<$0.001}
\pndef{e13d/cifar100-20t/lwf/separate/adaml21e-4-vs-adaml25e-4/probe/wins}{5/5}
\pndef{e13d/cifar100-20t/lwf/separate/adaml25e-4-vs-adam0/acc/ci}{[$-$47.5, $-$40.4]}
\pndef{e13d/cifar100-20t/lwf/separate/adaml25e-4-vs-adam0/acc/diff}{$-$43.9}
\pndef{e13d/cifar100-20t/lwf/separate/adaml25e-4-vs-adam0/acc/hw}{3.6}
\pndef{e13d/cifar100-20t/lwf/separate/adaml25e-4-vs-adam0/acc/n}{5}
\pndef{e13d/cifar100-20t/lwf/separate/adaml25e-4-vs-adam0/acc/p}{$<$0.001}
\pndef{e13d/cifar100-20t/lwf/separate/adaml25e-4-vs-adam0/acc/wins}{0/5}
\pndef{e13d/cifar100-20t/lwf/separate/adaml25e-4-vs-adam0/probe/ci}{[$-$21.4, $-$13.3]}
\pndef{e13d/cifar100-20t/lwf/separate/adaml25e-4-vs-adam0/probe/diff}{$-$17.3}
\pndef{e13d/cifar100-20t/lwf/separate/adaml25e-4-vs-adam0/probe/hw}{4.0}
\pndef{e13d/cifar100-20t/lwf/separate/adaml25e-4-vs-adam0/probe/n}{5}
\pndef{e13d/cifar100-20t/lwf/separate/adaml25e-4-vs-adam0/probe/p}{$<$0.001}
\pndef{e13d/cifar100-20t/lwf/separate/adaml25e-4-vs-adam0/probe/wins}{0/5}
\pndef{e13d/cifar100-20t/lwf/separate/adaml25e-4-vs-adaml21e-4/acc/ci}{[$-$29.9, $-$24.7]}
\pndef{e13d/cifar100-20t/lwf/separate/adaml25e-4-vs-adaml21e-4/acc/diff}{$-$27.3}
\pndef{e13d/cifar100-20t/lwf/separate/adaml25e-4-vs-adaml21e-4/acc/hw}{2.6}
\pndef{e13d/cifar100-20t/lwf/separate/adaml25e-4-vs-adaml21e-4/acc/n}{5}
\pndef{e13d/cifar100-20t/lwf/separate/adaml25e-4-vs-adaml21e-4/acc/p}{$<$0.001}
\pndef{e13d/cifar100-20t/lwf/separate/adaml25e-4-vs-adaml21e-4/acc/wins}{0/5}
\pndef{e13d/cifar100-20t/lwf/separate/adaml25e-4-vs-adaml21e-4/probe/ci}{[$-$17.6, $-$10.4]}
\pndef{e13d/cifar100-20t/lwf/separate/adaml25e-4-vs-adaml21e-4/probe/diff}{$-$14.0}
\pndef{e13d/cifar100-20t/lwf/separate/adaml25e-4-vs-adaml21e-4/probe/hw}{3.6}
\pndef{e13d/cifar100-20t/lwf/separate/adaml25e-4-vs-adaml21e-4/probe/n}{5}
\pndef{e13d/cifar100-20t/lwf/separate/adaml25e-4-vs-adaml21e-4/probe/p}{$<$0.001}
\pndef{e13d/cifar100-20t/lwf/separate/adaml25e-4-vs-adaml21e-4/probe/wins}{0/5}
\pndef{e13d/cifar100-20t/lwf/shared/adaml21e-3-vs-adam0/acc/ci}{[$-$47.0, $-$45.1]}
\pndef{e13d/cifar100-20t/lwf/shared/adaml21e-3-vs-adam0/acc/diff}{$-$46.0}
\pndef{e13d/cifar100-20t/lwf/shared/adaml21e-3-vs-adam0/acc/hw}{0.9}
\pndef{e13d/cifar100-20t/lwf/shared/adaml21e-3-vs-adam0/acc/n}{5}
\pndef{e13d/cifar100-20t/lwf/shared/adaml21e-3-vs-adam0/acc/p}{$<$0.001}
\pndef{e13d/cifar100-20t/lwf/shared/adaml21e-3-vs-adam0/acc/wins}{0/5}
\pndef{e13d/cifar100-20t/lwf/shared/adaml21e-3-vs-adam0/probe/ci}{[$-$26.4, $-$20.4]}
\pndef{e13d/cifar100-20t/lwf/shared/adaml21e-3-vs-adam0/probe/diff}{$-$23.4}
\pndef{e13d/cifar100-20t/lwf/shared/adaml21e-3-vs-adam0/probe/hw}{3.0}
\pndef{e13d/cifar100-20t/lwf/shared/adaml21e-3-vs-adam0/probe/n}{5}
\pndef{e13d/cifar100-20t/lwf/shared/adaml21e-3-vs-adam0/probe/p}{$<$0.001}
\pndef{e13d/cifar100-20t/lwf/shared/adaml21e-3-vs-adam0/probe/wins}{0/5}
\pndef{e13d/cifar100-20t/lwf/shared/adaml21e-3-vs-adaml21e-4/acc/ci}{[$-$33.1, $-$25.1]}
\pndef{e13d/cifar100-20t/lwf/shared/adaml21e-3-vs-adaml21e-4/acc/diff}{$-$29.1}
\pndef{e13d/cifar100-20t/lwf/shared/adaml21e-3-vs-adaml21e-4/acc/hw}{4.0}
\pndef{e13d/cifar100-20t/lwf/shared/adaml21e-3-vs-adaml21e-4/acc/n}{5}
\pndef{e13d/cifar100-20t/lwf/shared/adaml21e-3-vs-adaml21e-4/acc/p}{$<$0.001}
\pndef{e13d/cifar100-20t/lwf/shared/adaml21e-3-vs-adaml21e-4/acc/wins}{0/5}
\pndef{e13d/cifar100-20t/lwf/shared/adaml21e-3-vs-adaml21e-4/probe/ci}{[$-$22.3, $-$17.7]}
\pndef{e13d/cifar100-20t/lwf/shared/adaml21e-3-vs-adaml21e-4/probe/diff}{$-$20.0}
\pndef{e13d/cifar100-20t/lwf/shared/adaml21e-3-vs-adaml21e-4/probe/hw}{2.3}
\pndef{e13d/cifar100-20t/lwf/shared/adaml21e-3-vs-adaml21e-4/probe/n}{5}
\pndef{e13d/cifar100-20t/lwf/shared/adaml21e-3-vs-adaml21e-4/probe/p}{$<$0.001}
\pndef{e13d/cifar100-20t/lwf/shared/adaml21e-3-vs-adaml21e-4/probe/wins}{0/5}
\pndef{e13d/cifar100-20t/lwf/shared/adaml21e-3-vs-adaml21e-5/acc/ci}{[$-$39.4, $-$38.8]}
\pndef{e13d/cifar100-20t/lwf/shared/adaml21e-3-vs-adaml21e-5/acc/diff}{$-$39.1}
\pndef{e13d/cifar100-20t/lwf/shared/adaml21e-3-vs-adaml21e-5/acc/hw}{0.3}
\pndef{e13d/cifar100-20t/lwf/shared/adaml21e-3-vs-adaml21e-5/acc/n}{5}
\pndef{e13d/cifar100-20t/lwf/shared/adaml21e-3-vs-adaml21e-5/acc/p}{$<$0.001}
\pndef{e13d/cifar100-20t/lwf/shared/adaml21e-3-vs-adaml21e-5/acc/wins}{0/5}
\pndef{e13d/cifar100-20t/lwf/shared/adaml21e-3-vs-adaml21e-5/probe/ci}{[$-$25.3, $-$19.6]}
\pndef{e13d/cifar100-20t/lwf/shared/adaml21e-3-vs-adaml21e-5/probe/diff}{$-$22.4}
\pndef{e13d/cifar100-20t/lwf/shared/adaml21e-3-vs-adaml21e-5/probe/hw}{2.9}
\pndef{e13d/cifar100-20t/lwf/shared/adaml21e-3-vs-adaml21e-5/probe/n}{5}
\pndef{e13d/cifar100-20t/lwf/shared/adaml21e-3-vs-adaml21e-5/probe/p}{$<$0.001}
\pndef{e13d/cifar100-20t/lwf/shared/adaml21e-3-vs-adaml21e-5/probe/wins}{0/5}
\pndef{e13d/cifar100-20t/lwf/shared/adaml21e-3-vs-adaml23e-5/acc/ci}{[$-$39.5, $-$32.8]}
\pndef{e13d/cifar100-20t/lwf/shared/adaml21e-3-vs-adaml23e-5/acc/diff}{$-$36.1}
\pndef{e13d/cifar100-20t/lwf/shared/adaml21e-3-vs-adaml23e-5/acc/hw}{3.3}
\pndef{e13d/cifar100-20t/lwf/shared/adaml21e-3-vs-adaml23e-5/acc/n}{5}
\pndef{e13d/cifar100-20t/lwf/shared/adaml21e-3-vs-adaml23e-5/acc/p}{$<$0.001}
\pndef{e13d/cifar100-20t/lwf/shared/adaml21e-3-vs-adaml23e-5/acc/wins}{0/5}
\pndef{e13d/cifar100-20t/lwf/shared/adaml21e-3-vs-adaml23e-5/probe/ci}{[$-$23.8, $-$19.3]}
\pndef{e13d/cifar100-20t/lwf/shared/adaml21e-3-vs-adaml23e-5/probe/diff}{$-$21.5}
\pndef{e13d/cifar100-20t/lwf/shared/adaml21e-3-vs-adaml23e-5/probe/hw}{2.2}
\pndef{e13d/cifar100-20t/lwf/shared/adaml21e-3-vs-adaml23e-5/probe/n}{5}
\pndef{e13d/cifar100-20t/lwf/shared/adaml21e-3-vs-adaml23e-5/probe/p}{$<$0.001}
\pndef{e13d/cifar100-20t/lwf/shared/adaml21e-3-vs-adaml23e-5/probe/wins}{0/5}
\pndef{e13d/cifar100-20t/lwf/shared/adaml21e-3-vs-adaml25e-4/acc/ci}{[$-$6.8, $+$0.5]}
\pndef{e13d/cifar100-20t/lwf/shared/adaml21e-3-vs-adaml25e-4/acc/diff}{$-$3.1}
\pndef{e13d/cifar100-20t/lwf/shared/adaml21e-3-vs-adaml25e-4/acc/hw}{3.7}
\pndef{e13d/cifar100-20t/lwf/shared/adaml21e-3-vs-adaml25e-4/acc/n}{5}
\pndef{e13d/cifar100-20t/lwf/shared/adaml21e-3-vs-adaml25e-4/acc/p}{0.077}
\pndef{e13d/cifar100-20t/lwf/shared/adaml21e-3-vs-adaml25e-4/acc/wins}{0/5}
\pndef{e13d/cifar100-20t/lwf/shared/adaml21e-3-vs-adaml25e-4/probe/ci}{[$-$8.1, $-$4.1]}
\pndef{e13d/cifar100-20t/lwf/shared/adaml21e-3-vs-adaml25e-4/probe/diff}{$-$6.1}
\pndef{e13d/cifar100-20t/lwf/shared/adaml21e-3-vs-adaml25e-4/probe/hw}{2.0}
\pndef{e13d/cifar100-20t/lwf/shared/adaml21e-3-vs-adaml25e-4/probe/n}{5}
\pndef{e13d/cifar100-20t/lwf/shared/adaml21e-3-vs-adaml25e-4/probe/p}{0.001}
\pndef{e13d/cifar100-20t/lwf/shared/adaml21e-3-vs-adaml25e-4/probe/wins}{0/5}
\pndef{e13d/cifar100-20t/lwf/shared/adaml21e-3-vs-adamw0.05/acc/ci}{[$-$46.9, $-$43.3]}
\pndef{e13d/cifar100-20t/lwf/shared/adaml21e-3-vs-adamw0.05/acc/diff}{$-$45.1}
\pndef{e13d/cifar100-20t/lwf/shared/adaml21e-3-vs-adamw0.05/acc/hw}{1.8}
\pndef{e13d/cifar100-20t/lwf/shared/adaml21e-3-vs-adamw0.05/acc/n}{5}
\pndef{e13d/cifar100-20t/lwf/shared/adaml21e-3-vs-adamw0.05/acc/p}{$<$0.001}
\pndef{e13d/cifar100-20t/lwf/shared/adaml21e-3-vs-adamw0.05/acc/wins}{0/5}
\pndef{e13d/cifar100-20t/lwf/shared/adaml21e-3-vs-adamw0.05/probe/ci}{[$-$26.2, $-$20.1]}
\pndef{e13d/cifar100-20t/lwf/shared/adaml21e-3-vs-adamw0.05/probe/diff}{$-$23.2}
\pndef{e13d/cifar100-20t/lwf/shared/adaml21e-3-vs-adamw0.05/probe/hw}{3.1}
\pndef{e13d/cifar100-20t/lwf/shared/adaml21e-3-vs-adamw0.05/probe/n}{5}
\pndef{e13d/cifar100-20t/lwf/shared/adaml21e-3-vs-adamw0.05/probe/p}{$<$0.001}
\pndef{e13d/cifar100-20t/lwf/shared/adaml21e-3-vs-adamw0.05/probe/wins}{0/5}
\pndef{e13d/cifar100-20t/lwf/shared/adaml21e-3-vs-adamw0.1/acc/ci}{[$-$45.9, $-$43.2]}
\pndef{e13d/cifar100-20t/lwf/shared/adaml21e-3-vs-adamw0.1/acc/diff}{$-$44.6}
\pndef{e13d/cifar100-20t/lwf/shared/adaml21e-3-vs-adamw0.1/acc/hw}{1.4}
\pndef{e13d/cifar100-20t/lwf/shared/adaml21e-3-vs-adamw0.1/acc/n}{5}
\pndef{e13d/cifar100-20t/lwf/shared/adaml21e-3-vs-adamw0.1/acc/p}{$<$0.001}
\pndef{e13d/cifar100-20t/lwf/shared/adaml21e-3-vs-adamw0.1/acc/wins}{0/5}
\pndef{e13d/cifar100-20t/lwf/shared/adaml21e-3-vs-adamw0.1/probe/ci}{[$-$26.0, $-$20.3]}
\pndef{e13d/cifar100-20t/lwf/shared/adaml21e-3-vs-adamw0.1/probe/diff}{$-$23.1}
\pndef{e13d/cifar100-20t/lwf/shared/adaml21e-3-vs-adamw0.1/probe/hw}{2.8}
\pndef{e13d/cifar100-20t/lwf/shared/adaml21e-3-vs-adamw0.1/probe/n}{5}
\pndef{e13d/cifar100-20t/lwf/shared/adaml21e-3-vs-adamw0.1/probe/p}{$<$0.001}
\pndef{e13d/cifar100-20t/lwf/shared/adaml21e-3-vs-adamw0.1/probe/wins}{0/5}
\pndef{e13d/cifar100-20t/lwf/shared/adaml21e-3-vs-adamw1e-2/acc/ci}{[$-$47.4, $-$44.2]}
\pndef{e13d/cifar100-20t/lwf/shared/adaml21e-3-vs-adamw1e-2/acc/diff}{$-$45.8}
\pndef{e13d/cifar100-20t/lwf/shared/adaml21e-3-vs-adamw1e-2/acc/hw}{1.6}
\pndef{e13d/cifar100-20t/lwf/shared/adaml21e-3-vs-adamw1e-2/acc/n}{5}
\pndef{e13d/cifar100-20t/lwf/shared/adaml21e-3-vs-adamw1e-2/acc/p}{$<$0.001}
\pndef{e13d/cifar100-20t/lwf/shared/adaml21e-3-vs-adamw1e-2/acc/wins}{0/5}
\pndef{e13d/cifar100-20t/lwf/shared/adaml21e-3-vs-adamw1e-2/probe/ci}{[$-$26.2, $-$20.2]}
\pndef{e13d/cifar100-20t/lwf/shared/adaml21e-3-vs-adamw1e-2/probe/diff}{$-$23.2}
\pndef{e13d/cifar100-20t/lwf/shared/adaml21e-3-vs-adamw1e-2/probe/hw}{3.0}
\pndef{e13d/cifar100-20t/lwf/shared/adaml21e-3-vs-adamw1e-2/probe/n}{5}
\pndef{e13d/cifar100-20t/lwf/shared/adaml21e-3-vs-adamw1e-2/probe/p}{$<$0.001}
\pndef{e13d/cifar100-20t/lwf/shared/adaml21e-3-vs-adamw1e-2/probe/wins}{0/5}
\pndef{e13d/cifar100-20t/lwf/shared/adaml21e-3-vs-adamw1e-3/acc/ci}{[$-$48.1, $-$44.9]}
\pndef{e13d/cifar100-20t/lwf/shared/adaml21e-3-vs-adamw1e-3/acc/diff}{$-$46.5}
\pndef{e13d/cifar100-20t/lwf/shared/adaml21e-3-vs-adamw1e-3/acc/hw}{1.6}
\pndef{e13d/cifar100-20t/lwf/shared/adaml21e-3-vs-adamw1e-3/acc/n}{5}
\pndef{e13d/cifar100-20t/lwf/shared/adaml21e-3-vs-adamw1e-3/acc/p}{$<$0.001}
\pndef{e13d/cifar100-20t/lwf/shared/adaml21e-3-vs-adamw1e-3/acc/wins}{0/5}
\pndef{e13d/cifar100-20t/lwf/shared/adaml21e-3-vs-adamw1e-3/probe/ci}{[$-$26.5, $-$20.1]}
\pndef{e13d/cifar100-20t/lwf/shared/adaml21e-3-vs-adamw1e-3/probe/diff}{$-$23.3}
\pndef{e13d/cifar100-20t/lwf/shared/adaml21e-3-vs-adamw1e-3/probe/hw}{3.2}
\pndef{e13d/cifar100-20t/lwf/shared/adaml21e-3-vs-adamw1e-3/probe/n}{5}
\pndef{e13d/cifar100-20t/lwf/shared/adaml21e-3-vs-adamw1e-3/probe/p}{$<$0.001}
\pndef{e13d/cifar100-20t/lwf/shared/adaml21e-3-vs-adamw1e-3/probe/wins}{0/5}
\pndef{e13d/cifar100-20t/lwf/shared/adaml21e-3-vs-adamw1e-4/acc/ci}{[$-$47.2, $-$45.4]}
\pndef{e13d/cifar100-20t/lwf/shared/adaml21e-3-vs-adamw1e-4/acc/diff}{$-$46.3}
\pndef{e13d/cifar100-20t/lwf/shared/adaml21e-3-vs-adamw1e-4/acc/hw}{0.9}
\pndef{e13d/cifar100-20t/lwf/shared/adaml21e-3-vs-adamw1e-4/acc/n}{5}
\pndef{e13d/cifar100-20t/lwf/shared/adaml21e-3-vs-adamw1e-4/acc/p}{$<$0.001}
\pndef{e13d/cifar100-20t/lwf/shared/adaml21e-3-vs-adamw1e-4/acc/wins}{0/5}
\pndef{e13d/cifar100-20t/lwf/shared/adaml21e-3-vs-adamw1e-4/probe/ci}{[$-$26.3, $-$20.1]}
\pndef{e13d/cifar100-20t/lwf/shared/adaml21e-3-vs-adamw1e-4/probe/diff}{$-$23.2}
\pndef{e13d/cifar100-20t/lwf/shared/adaml21e-3-vs-adamw1e-4/probe/hw}{3.1}
\pndef{e13d/cifar100-20t/lwf/shared/adaml21e-3-vs-adamw1e-4/probe/n}{5}
\pndef{e13d/cifar100-20t/lwf/shared/adaml21e-3-vs-adamw1e-4/probe/p}{$<$0.001}
\pndef{e13d/cifar100-20t/lwf/shared/adaml21e-3-vs-adamw1e-4/probe/wins}{0/5}
\pndef{e13d/cifar100-20t/lwf/shared/adaml21e-3-vs-sgd1e-4/acc/ci}{[$-$48.8, $-$45.8]}
\pndef{e13d/cifar100-20t/lwf/shared/adaml21e-3-vs-sgd1e-4/acc/diff}{$-$47.3}
\pndef{e13d/cifar100-20t/lwf/shared/adaml21e-3-vs-sgd1e-4/acc/hw}{1.5}
\pndef{e13d/cifar100-20t/lwf/shared/adaml21e-3-vs-sgd1e-4/acc/n}{5}
\pndef{e13d/cifar100-20t/lwf/shared/adaml21e-3-vs-sgd1e-4/acc/p}{$<$0.001}
\pndef{e13d/cifar100-20t/lwf/shared/adaml21e-3-vs-sgd1e-4/acc/wins}{0/5}
\pndef{e13d/cifar100-20t/lwf/shared/adaml21e-3-vs-sgd1e-4/probe/ci}{[$-$24.5, $-$17.2]}
\pndef{e13d/cifar100-20t/lwf/shared/adaml21e-3-vs-sgd1e-4/probe/diff}{$-$20.9}
\pndef{e13d/cifar100-20t/lwf/shared/adaml21e-3-vs-sgd1e-4/probe/hw}{3.6}
\pndef{e13d/cifar100-20t/lwf/shared/adaml21e-3-vs-sgd1e-4/probe/n}{5}
\pndef{e13d/cifar100-20t/lwf/shared/adaml21e-3-vs-sgd1e-4/probe/p}{$<$0.001}
\pndef{e13d/cifar100-20t/lwf/shared/adaml21e-3-vs-sgd1e-4/probe/wins}{0/5}
\pndef{e13d/cifar100-20t/lwf/shared/adaml21e-4-vs-adam0/acc/ci}{[$-$18.8, $-$14.9]}
\pndef{e13d/cifar100-20t/lwf/shared/adaml21e-4-vs-adam0/acc/diff}{$-$16.8}
\pndef{e13d/cifar100-20t/lwf/shared/adaml21e-4-vs-adam0/acc/hw}{1.9}
\pndef{e13d/cifar100-20t/lwf/shared/adaml21e-4-vs-adam0/acc/n}{10}
\pndef{e13d/cifar100-20t/lwf/shared/adaml21e-4-vs-adam0/acc/p}{$<$0.001}
\pndef{e13d/cifar100-20t/lwf/shared/adaml21e-4-vs-adam0/acc/wins}{0/10}
\pndef{e13d/cifar100-20t/lwf/shared/adaml21e-4-vs-adam0/probe/ci}{[$-$3.9, $-$2.6]}
\pndef{e13d/cifar100-20t/lwf/shared/adaml21e-4-vs-adam0/probe/diff}{$-$3.3}
\pndef{e13d/cifar100-20t/lwf/shared/adaml21e-4-vs-adam0/probe/hw}{0.6}
\pndef{e13d/cifar100-20t/lwf/shared/adaml21e-4-vs-adam0/probe/n}{10}
\pndef{e13d/cifar100-20t/lwf/shared/adaml21e-4-vs-adam0/probe/p}{$<$0.001}
\pndef{e13d/cifar100-20t/lwf/shared/adaml21e-4-vs-adam0/probe/wins}{0/10}
\pndef{e13d/cifar100-20t/lwf/shared/adaml21e-4-vs-adaml21e-3/acc/ci}{[$+$25.1, $+$33.1]}
\pndef{e13d/cifar100-20t/lwf/shared/adaml21e-4-vs-adaml21e-3/acc/diff}{$+$29.1}
\pndef{e13d/cifar100-20t/lwf/shared/adaml21e-4-vs-adaml21e-3/acc/hw}{4.0}
\pndef{e13d/cifar100-20t/lwf/shared/adaml21e-4-vs-adaml21e-3/acc/n}{5}
\pndef{e13d/cifar100-20t/lwf/shared/adaml21e-4-vs-adaml21e-3/acc/p}{$<$0.001}
\pndef{e13d/cifar100-20t/lwf/shared/adaml21e-4-vs-adaml21e-3/acc/wins}{5/5}
\pndef{e13d/cifar100-20t/lwf/shared/adaml21e-4-vs-adaml21e-3/probe/ci}{[$+$17.7, $+$22.3]}
\pndef{e13d/cifar100-20t/lwf/shared/adaml21e-4-vs-adaml21e-3/probe/diff}{$+$20.0}
\pndef{e13d/cifar100-20t/lwf/shared/adaml21e-4-vs-adaml21e-3/probe/hw}{2.3}
\pndef{e13d/cifar100-20t/lwf/shared/adaml21e-4-vs-adaml21e-3/probe/n}{5}
\pndef{e13d/cifar100-20t/lwf/shared/adaml21e-4-vs-adaml21e-3/probe/p}{$<$0.001}
\pndef{e13d/cifar100-20t/lwf/shared/adaml21e-4-vs-adaml21e-3/probe/wins}{5/5}
\pndef{e13d/cifar100-20t/lwf/shared/adaml21e-4-vs-adaml21e-5/acc/ci}{[$-$14.0, $-$5.9]}
\pndef{e13d/cifar100-20t/lwf/shared/adaml21e-4-vs-adaml21e-5/acc/diff}{$-$10.0}
\pndef{e13d/cifar100-20t/lwf/shared/adaml21e-4-vs-adaml21e-5/acc/hw}{4.0}
\pndef{e13d/cifar100-20t/lwf/shared/adaml21e-4-vs-adaml21e-5/acc/n}{5}
\pndef{e13d/cifar100-20t/lwf/shared/adaml21e-4-vs-adaml21e-5/acc/p}{0.002}
\pndef{e13d/cifar100-20t/lwf/shared/adaml21e-4-vs-adaml21e-5/acc/wins}{0/5}
\pndef{e13d/cifar100-20t/lwf/shared/adaml21e-4-vs-adaml21e-5/probe/ci}{[$-$3.2, $-$1.6]}
\pndef{e13d/cifar100-20t/lwf/shared/adaml21e-4-vs-adaml21e-5/probe/diff}{$-$2.4}
\pndef{e13d/cifar100-20t/lwf/shared/adaml21e-4-vs-adaml21e-5/probe/hw}{0.8}
\pndef{e13d/cifar100-20t/lwf/shared/adaml21e-4-vs-adaml21e-5/probe/n}{5}
\pndef{e13d/cifar100-20t/lwf/shared/adaml21e-4-vs-adaml21e-5/probe/p}{0.001}
\pndef{e13d/cifar100-20t/lwf/shared/adaml21e-4-vs-adaml21e-5/probe/wins}{0/5}
\pndef{e13d/cifar100-20t/lwf/shared/adaml21e-4-vs-adaml23e-5/acc/ci}{[$-$8.5, $-$5.6]}
\pndef{e13d/cifar100-20t/lwf/shared/adaml21e-4-vs-adaml23e-5/acc/diff}{$-$7.1}
\pndef{e13d/cifar100-20t/lwf/shared/adaml21e-4-vs-adaml23e-5/acc/hw}{1.5}
\pndef{e13d/cifar100-20t/lwf/shared/adaml21e-4-vs-adaml23e-5/acc/n}{5}
\pndef{e13d/cifar100-20t/lwf/shared/adaml21e-4-vs-adaml23e-5/acc/p}{$<$0.001}
\pndef{e13d/cifar100-20t/lwf/shared/adaml21e-4-vs-adaml23e-5/acc/wins}{0/5}
\pndef{e13d/cifar100-20t/lwf/shared/adaml21e-4-vs-adaml23e-5/probe/ci}{[$-$2.3, $-$0.7]}
\pndef{e13d/cifar100-20t/lwf/shared/adaml21e-4-vs-adaml23e-5/probe/diff}{$-$1.5}
\pndef{e13d/cifar100-20t/lwf/shared/adaml21e-4-vs-adaml23e-5/probe/hw}{0.8}
\pndef{e13d/cifar100-20t/lwf/shared/adaml21e-4-vs-adaml23e-5/probe/n}{5}
\pndef{e13d/cifar100-20t/lwf/shared/adaml21e-4-vs-adaml23e-5/probe/p}{0.006}
\pndef{e13d/cifar100-20t/lwf/shared/adaml21e-4-vs-adaml23e-5/probe/wins}{0/5}
\pndef{e13d/cifar100-20t/lwf/shared/adaml21e-4-vs-adaml25e-4/acc/ci}{[$+$23.5, $+$28.3]}
\pndef{e13d/cifar100-20t/lwf/shared/adaml21e-4-vs-adaml25e-4/acc/diff}{$+$25.9}
\pndef{e13d/cifar100-20t/lwf/shared/adaml21e-4-vs-adaml25e-4/acc/hw}{2.4}
\pndef{e13d/cifar100-20t/lwf/shared/adaml21e-4-vs-adaml25e-4/acc/n}{5}
\pndef{e13d/cifar100-20t/lwf/shared/adaml21e-4-vs-adaml25e-4/acc/p}{$<$0.001}
\pndef{e13d/cifar100-20t/lwf/shared/adaml21e-4-vs-adaml25e-4/acc/wins}{5/5}
\pndef{e13d/cifar100-20t/lwf/shared/adaml21e-4-vs-adaml25e-4/probe/ci}{[$+$10.0, $+$17.8]}
\pndef{e13d/cifar100-20t/lwf/shared/adaml21e-4-vs-adaml25e-4/probe/diff}{$+$13.9}
\pndef{e13d/cifar100-20t/lwf/shared/adaml21e-4-vs-adaml25e-4/probe/hw}{3.9}
\pndef{e13d/cifar100-20t/lwf/shared/adaml21e-4-vs-adaml25e-4/probe/n}{5}
\pndef{e13d/cifar100-20t/lwf/shared/adaml21e-4-vs-adaml25e-4/probe/p}{$<$0.001}
\pndef{e13d/cifar100-20t/lwf/shared/adaml21e-4-vs-adaml25e-4/probe/wins}{5/5}
\pndef{e13d/cifar100-20t/lwf/shared/adaml21e-4-vs-adamw0.05/acc/ci}{[$-$17.7, $-$14.1]}
\pndef{e13d/cifar100-20t/lwf/shared/adaml21e-4-vs-adamw0.05/acc/diff}{$-$15.9}
\pndef{e13d/cifar100-20t/lwf/shared/adaml21e-4-vs-adamw0.05/acc/hw}{1.8}
\pndef{e13d/cifar100-20t/lwf/shared/adaml21e-4-vs-adamw0.05/acc/n}{10}
\pndef{e13d/cifar100-20t/lwf/shared/adaml21e-4-vs-adamw0.05/acc/p}{$<$0.001}
\pndef{e13d/cifar100-20t/lwf/shared/adaml21e-4-vs-adamw0.05/acc/wins}{0/10}
\pndef{e13d/cifar100-20t/lwf/shared/adaml21e-4-vs-adamw0.05/probe/ci}{[$-$3.7, $-$2.2]}
\pndef{e13d/cifar100-20t/lwf/shared/adaml21e-4-vs-adamw0.05/probe/diff}{$-$3.0}
\pndef{e13d/cifar100-20t/lwf/shared/adaml21e-4-vs-adamw0.05/probe/hw}{0.7}
\pndef{e13d/cifar100-20t/lwf/shared/adaml21e-4-vs-adamw0.05/probe/n}{10}
\pndef{e13d/cifar100-20t/lwf/shared/adaml21e-4-vs-adamw0.05/probe/p}{$<$0.001}
\pndef{e13d/cifar100-20t/lwf/shared/adaml21e-4-vs-adamw0.05/probe/wins}{0/10}
\pndef{e13d/cifar100-20t/lwf/shared/adaml21e-4-vs-adamw0.1/acc/ci}{[$-$19.1, $-$11.9]}
\pndef{e13d/cifar100-20t/lwf/shared/adaml21e-4-vs-adamw0.1/acc/diff}{$-$15.5}
\pndef{e13d/cifar100-20t/lwf/shared/adaml21e-4-vs-adamw0.1/acc/hw}{3.6}
\pndef{e13d/cifar100-20t/lwf/shared/adaml21e-4-vs-adamw0.1/acc/n}{5}
\pndef{e13d/cifar100-20t/lwf/shared/adaml21e-4-vs-adamw0.1/acc/p}{$<$0.001}
\pndef{e13d/cifar100-20t/lwf/shared/adaml21e-4-vs-adamw0.1/acc/wins}{0/5}
\pndef{e13d/cifar100-20t/lwf/shared/adaml21e-4-vs-adamw0.1/probe/ci}{[$-$3.9, $-$2.4]}
\pndef{e13d/cifar100-20t/lwf/shared/adaml21e-4-vs-adamw0.1/probe/diff}{$-$3.1}
\pndef{e13d/cifar100-20t/lwf/shared/adaml21e-4-vs-adamw0.1/probe/hw}{0.8}
\pndef{e13d/cifar100-20t/lwf/shared/adaml21e-4-vs-adamw0.1/probe/n}{5}
\pndef{e13d/cifar100-20t/lwf/shared/adaml21e-4-vs-adamw0.1/probe/p}{$<$0.001}
\pndef{e13d/cifar100-20t/lwf/shared/adaml21e-4-vs-adamw0.1/probe/wins}{0/5}
\pndef{e13d/cifar100-20t/lwf/shared/adaml21e-4-vs-adamw1e-2/acc/ci}{[$-$20.3, $-$13.2]}
\pndef{e13d/cifar100-20t/lwf/shared/adaml21e-4-vs-adamw1e-2/acc/diff}{$-$16.7}
\pndef{e13d/cifar100-20t/lwf/shared/adaml21e-4-vs-adamw1e-2/acc/hw}{3.5}
\pndef{e13d/cifar100-20t/lwf/shared/adaml21e-4-vs-adamw1e-2/acc/n}{5}
\pndef{e13d/cifar100-20t/lwf/shared/adaml21e-4-vs-adamw1e-2/acc/p}{$<$0.001}
\pndef{e13d/cifar100-20t/lwf/shared/adaml21e-4-vs-adamw1e-2/acc/wins}{0/5}
\pndef{e13d/cifar100-20t/lwf/shared/adaml21e-4-vs-adamw1e-2/probe/ci}{[$-$4.2, $-$2.2]}
\pndef{e13d/cifar100-20t/lwf/shared/adaml21e-4-vs-adamw1e-2/probe/diff}{$-$3.2}
\pndef{e13d/cifar100-20t/lwf/shared/adaml21e-4-vs-adamw1e-2/probe/hw}{1.0}
\pndef{e13d/cifar100-20t/lwf/shared/adaml21e-4-vs-adamw1e-2/probe/n}{5}
\pndef{e13d/cifar100-20t/lwf/shared/adaml21e-4-vs-adamw1e-2/probe/p}{$<$0.001}
\pndef{e13d/cifar100-20t/lwf/shared/adaml21e-4-vs-adamw1e-2/probe/wins}{0/5}
\pndef{e13d/cifar100-20t/lwf/shared/adaml21e-4-vs-adamw1e-3/acc/ci}{[$-$19.9, $-$14.9]}
\pndef{e13d/cifar100-20t/lwf/shared/adaml21e-4-vs-adamw1e-3/acc/diff}{$-$17.4}
\pndef{e13d/cifar100-20t/lwf/shared/adaml21e-4-vs-adamw1e-3/acc/hw}{2.5}
\pndef{e13d/cifar100-20t/lwf/shared/adaml21e-4-vs-adamw1e-3/acc/n}{5}
\pndef{e13d/cifar100-20t/lwf/shared/adaml21e-4-vs-adamw1e-3/acc/p}{$<$0.001}
\pndef{e13d/cifar100-20t/lwf/shared/adaml21e-4-vs-adamw1e-3/acc/wins}{0/5}
\pndef{e13d/cifar100-20t/lwf/shared/adaml21e-4-vs-adamw1e-3/probe/ci}{[$-$4.5, $-$2.1]}
\pndef{e13d/cifar100-20t/lwf/shared/adaml21e-4-vs-adamw1e-3/probe/diff}{$-$3.3}
\pndef{e13d/cifar100-20t/lwf/shared/adaml21e-4-vs-adamw1e-3/probe/hw}{1.2}
\pndef{e13d/cifar100-20t/lwf/shared/adaml21e-4-vs-adamw1e-3/probe/n}{5}
\pndef{e13d/cifar100-20t/lwf/shared/adaml21e-4-vs-adamw1e-3/probe/p}{0.002}
\pndef{e13d/cifar100-20t/lwf/shared/adaml21e-4-vs-adamw1e-3/probe/wins}{0/5}
\pndef{e13d/cifar100-20t/lwf/shared/adaml21e-4-vs-adamw1e-4/acc/ci}{[$-$20.7, $-$13.7]}
\pndef{e13d/cifar100-20t/lwf/shared/adaml21e-4-vs-adamw1e-4/acc/diff}{$-$17.2}
\pndef{e13d/cifar100-20t/lwf/shared/adaml21e-4-vs-adamw1e-4/acc/hw}{3.5}
\pndef{e13d/cifar100-20t/lwf/shared/adaml21e-4-vs-adamw1e-4/acc/n}{5}
\pndef{e13d/cifar100-20t/lwf/shared/adaml21e-4-vs-adamw1e-4/acc/p}{$<$0.001}
\pndef{e13d/cifar100-20t/lwf/shared/adaml21e-4-vs-adamw1e-4/acc/wins}{0/5}
\pndef{e13d/cifar100-20t/lwf/shared/adaml21e-4-vs-adamw1e-4/probe/ci}{[$-$4.3, $-$2.2]}
\pndef{e13d/cifar100-20t/lwf/shared/adaml21e-4-vs-adamw1e-4/probe/diff}{$-$3.2}
\pndef{e13d/cifar100-20t/lwf/shared/adaml21e-4-vs-adamw1e-4/probe/hw}{1.1}
\pndef{e13d/cifar100-20t/lwf/shared/adaml21e-4-vs-adamw1e-4/probe/n}{5}
\pndef{e13d/cifar100-20t/lwf/shared/adaml21e-4-vs-adamw1e-4/probe/p}{0.001}
\pndef{e13d/cifar100-20t/lwf/shared/adaml21e-4-vs-adamw1e-4/probe/wins}{0/5}
\pndef{e13d/cifar100-20t/lwf/shared/adaml21e-4-vs-sgd1e-4/acc/ci}{[$-$22.9, $-$13.5]}
\pndef{e13d/cifar100-20t/lwf/shared/adaml21e-4-vs-sgd1e-4/acc/diff}{$-$18.2}
\pndef{e13d/cifar100-20t/lwf/shared/adaml21e-4-vs-sgd1e-4/acc/hw}{4.7}
\pndef{e13d/cifar100-20t/lwf/shared/adaml21e-4-vs-sgd1e-4/acc/n}{5}
\pndef{e13d/cifar100-20t/lwf/shared/adaml21e-4-vs-sgd1e-4/acc/p}{$<$0.001}
\pndef{e13d/cifar100-20t/lwf/shared/adaml21e-4-vs-sgd1e-4/acc/wins}{0/5}
\pndef{e13d/cifar100-20t/lwf/shared/adaml21e-4-vs-sgd1e-4/probe/ci}{[$-$2.5, $+$0.8]}
\pndef{e13d/cifar100-20t/lwf/shared/adaml21e-4-vs-sgd1e-4/probe/diff}{$-$0.9}
\pndef{e13d/cifar100-20t/lwf/shared/adaml21e-4-vs-sgd1e-4/probe/hw}{1.7}
\pndef{e13d/cifar100-20t/lwf/shared/adaml21e-4-vs-sgd1e-4/probe/n}{5}
\pndef{e13d/cifar100-20t/lwf/shared/adaml21e-4-vs-sgd1e-4/probe/p}{0.229}
\pndef{e13d/cifar100-20t/lwf/shared/adaml21e-4-vs-sgd1e-4/probe/wins}{1/5}
\pndef{e13d/cifar100-20t/lwf/shared/adaml21e-5-vs-adam0/acc/ci}{[$-$7.8, $-$6.2]}
\pndef{e13d/cifar100-20t/lwf/shared/adaml21e-5-vs-adam0/acc/diff}{$-$7.0}
\pndef{e13d/cifar100-20t/lwf/shared/adaml21e-5-vs-adam0/acc/hw}{0.8}
\pndef{e13d/cifar100-20t/lwf/shared/adaml21e-5-vs-adam0/acc/n}{5}
\pndef{e13d/cifar100-20t/lwf/shared/adaml21e-5-vs-adam0/acc/p}{$<$0.001}
\pndef{e13d/cifar100-20t/lwf/shared/adaml21e-5-vs-adam0/acc/wins}{0/5}
\pndef{e13d/cifar100-20t/lwf/shared/adaml21e-5-vs-adam0/probe/ci}{[$-$1.4, $-$0.6]}
\pndef{e13d/cifar100-20t/lwf/shared/adaml21e-5-vs-adam0/probe/diff}{$-$1.0}
\pndef{e13d/cifar100-20t/lwf/shared/adaml21e-5-vs-adam0/probe/hw}{0.4}
\pndef{e13d/cifar100-20t/lwf/shared/adaml21e-5-vs-adam0/probe/n}{5}
\pndef{e13d/cifar100-20t/lwf/shared/adaml21e-5-vs-adam0/probe/p}{0.002}
\pndef{e13d/cifar100-20t/lwf/shared/adaml21e-5-vs-adam0/probe/wins}{0/5}
\pndef{e13d/cifar100-20t/lwf/shared/adaml21e-5-vs-adaml21e-3/acc/ci}{[$+$38.8, $+$39.4]}
\pndef{e13d/cifar100-20t/lwf/shared/adaml21e-5-vs-adaml21e-3/acc/diff}{$+$39.1}
\pndef{e13d/cifar100-20t/lwf/shared/adaml21e-5-vs-adaml21e-3/acc/hw}{0.3}
\pndef{e13d/cifar100-20t/lwf/shared/adaml21e-5-vs-adaml21e-3/acc/n}{5}
\pndef{e13d/cifar100-20t/lwf/shared/adaml21e-5-vs-adaml21e-3/acc/p}{$<$0.001}
\pndef{e13d/cifar100-20t/lwf/shared/adaml21e-5-vs-adaml21e-3/acc/wins}{5/5}
\pndef{e13d/cifar100-20t/lwf/shared/adaml21e-5-vs-adaml21e-3/probe/ci}{[$+$19.6, $+$25.3]}
\pndef{e13d/cifar100-20t/lwf/shared/adaml21e-5-vs-adaml21e-3/probe/diff}{$+$22.4}
\pndef{e13d/cifar100-20t/lwf/shared/adaml21e-5-vs-adaml21e-3/probe/hw}{2.9}
\pndef{e13d/cifar100-20t/lwf/shared/adaml21e-5-vs-adaml21e-3/probe/n}{5}
\pndef{e13d/cifar100-20t/lwf/shared/adaml21e-5-vs-adaml21e-3/probe/p}{$<$0.001}
\pndef{e13d/cifar100-20t/lwf/shared/adaml21e-5-vs-adaml21e-3/probe/wins}{5/5}
\pndef{e13d/cifar100-20t/lwf/shared/adaml21e-5-vs-adaml21e-4/acc/ci}{[$+$5.9, $+$14.0]}
\pndef{e13d/cifar100-20t/lwf/shared/adaml21e-5-vs-adaml21e-4/acc/diff}{$+$10.0}
\pndef{e13d/cifar100-20t/lwf/shared/adaml21e-5-vs-adaml21e-4/acc/hw}{4.0}
\pndef{e13d/cifar100-20t/lwf/shared/adaml21e-5-vs-adaml21e-4/acc/n}{5}
\pndef{e13d/cifar100-20t/lwf/shared/adaml21e-5-vs-adaml21e-4/acc/p}{0.002}
\pndef{e13d/cifar100-20t/lwf/shared/adaml21e-5-vs-adaml21e-4/acc/wins}{5/5}
\pndef{e13d/cifar100-20t/lwf/shared/adaml21e-5-vs-adaml21e-4/probe/ci}{[$+$1.6, $+$3.2]}
\pndef{e13d/cifar100-20t/lwf/shared/adaml21e-5-vs-adaml21e-4/probe/diff}{$+$2.4}
\pndef{e13d/cifar100-20t/lwf/shared/adaml21e-5-vs-adaml21e-4/probe/hw}{0.8}
\pndef{e13d/cifar100-20t/lwf/shared/adaml21e-5-vs-adaml21e-4/probe/n}{5}
\pndef{e13d/cifar100-20t/lwf/shared/adaml21e-5-vs-adaml21e-4/probe/p}{0.001}
\pndef{e13d/cifar100-20t/lwf/shared/adaml21e-5-vs-adaml21e-4/probe/wins}{5/5}
\pndef{e13d/cifar100-20t/lwf/shared/adaml21e-5-vs-adaml23e-5/acc/ci}{[$-$0.4, $+$6.2]}
\pndef{e13d/cifar100-20t/lwf/shared/adaml21e-5-vs-adaml23e-5/acc/diff}{$+$2.9}
\pndef{e13d/cifar100-20t/lwf/shared/adaml21e-5-vs-adaml23e-5/acc/hw}{3.3}
\pndef{e13d/cifar100-20t/lwf/shared/adaml21e-5-vs-adaml23e-5/acc/n}{5}
\pndef{e13d/cifar100-20t/lwf/shared/adaml21e-5-vs-adaml23e-5/acc/p}{0.071}
\pndef{e13d/cifar100-20t/lwf/shared/adaml21e-5-vs-adaml23e-5/acc/wins}{5/5}
\pndef{e13d/cifar100-20t/lwf/shared/adaml21e-5-vs-adaml23e-5/probe/ci}{[$-$0.1, $+$1.8]}
\pndef{e13d/cifar100-20t/lwf/shared/adaml21e-5-vs-adaml23e-5/probe/diff}{$+$0.9}
\pndef{e13d/cifar100-20t/lwf/shared/adaml21e-5-vs-adaml23e-5/probe/hw}{1.0}
\pndef{e13d/cifar100-20t/lwf/shared/adaml21e-5-vs-adaml23e-5/probe/n}{5}
\pndef{e13d/cifar100-20t/lwf/shared/adaml21e-5-vs-adaml23e-5/probe/p}{0.065}
\pndef{e13d/cifar100-20t/lwf/shared/adaml21e-5-vs-adaml23e-5/probe/wins}{4/5}
\pndef{e13d/cifar100-20t/lwf/shared/adaml21e-5-vs-adaml25e-4/acc/ci}{[$+$32.1, $+$39.8]}
\pndef{e13d/cifar100-20t/lwf/shared/adaml21e-5-vs-adaml25e-4/acc/diff}{$+$35.9}
\pndef{e13d/cifar100-20t/lwf/shared/adaml21e-5-vs-adaml25e-4/acc/hw}{3.8}
\pndef{e13d/cifar100-20t/lwf/shared/adaml21e-5-vs-adaml25e-4/acc/n}{5}
\pndef{e13d/cifar100-20t/lwf/shared/adaml21e-5-vs-adaml25e-4/acc/p}{$<$0.001}
\pndef{e13d/cifar100-20t/lwf/shared/adaml21e-5-vs-adaml25e-4/acc/wins}{5/5}
\pndef{e13d/cifar100-20t/lwf/shared/adaml21e-5-vs-adaml25e-4/probe/ci}{[$+$11.7, $+$20.9]}
\pndef{e13d/cifar100-20t/lwf/shared/adaml21e-5-vs-adaml25e-4/probe/diff}{$+$16.3}
\pndef{e13d/cifar100-20t/lwf/shared/adaml21e-5-vs-adaml25e-4/probe/hw}{4.6}
\pndef{e13d/cifar100-20t/lwf/shared/adaml21e-5-vs-adaml25e-4/probe/n}{5}
\pndef{e13d/cifar100-20t/lwf/shared/adaml21e-5-vs-adaml25e-4/probe/p}{$<$0.001}
\pndef{e13d/cifar100-20t/lwf/shared/adaml21e-5-vs-adaml25e-4/probe/wins}{5/5}
\pndef{e13d/cifar100-20t/lwf/shared/adaml21e-5-vs-adamw0.05/acc/ci}{[$-$7.7, $-$4.4]}
\pndef{e13d/cifar100-20t/lwf/shared/adaml21e-5-vs-adamw0.05/acc/diff}{$-$6.1}
\pndef{e13d/cifar100-20t/lwf/shared/adaml21e-5-vs-adamw0.05/acc/hw}{1.7}
\pndef{e13d/cifar100-20t/lwf/shared/adaml21e-5-vs-adamw0.05/acc/n}{5}
\pndef{e13d/cifar100-20t/lwf/shared/adaml21e-5-vs-adamw0.05/acc/p}{$<$0.001}
\pndef{e13d/cifar100-20t/lwf/shared/adaml21e-5-vs-adamw0.05/acc/wins}{0/5}
\pndef{e13d/cifar100-20t/lwf/shared/adaml21e-5-vs-adamw0.05/probe/ci}{[$-$1.2, $-$0.4]}
\pndef{e13d/cifar100-20t/lwf/shared/adaml21e-5-vs-adamw0.05/probe/diff}{$-$0.8}
\pndef{e13d/cifar100-20t/lwf/shared/adaml21e-5-vs-adamw0.05/probe/hw}{0.4}
\pndef{e13d/cifar100-20t/lwf/shared/adaml21e-5-vs-adamw0.05/probe/n}{5}
\pndef{e13d/cifar100-20t/lwf/shared/adaml21e-5-vs-adamw0.05/probe/p}{0.006}
\pndef{e13d/cifar100-20t/lwf/shared/adaml21e-5-vs-adamw0.05/probe/wins}{0/5}
\pndef{e13d/cifar100-20t/lwf/shared/adaml21e-5-vs-adamw0.1/acc/ci}{[$-$6.9, $-$4.1]}
\pndef{e13d/cifar100-20t/lwf/shared/adaml21e-5-vs-adamw0.1/acc/diff}{$-$5.5}
\pndef{e13d/cifar100-20t/lwf/shared/adaml21e-5-vs-adamw0.1/acc/hw}{1.4}
\pndef{e13d/cifar100-20t/lwf/shared/adaml21e-5-vs-adamw0.1/acc/n}{5}
\pndef{e13d/cifar100-20t/lwf/shared/adaml21e-5-vs-adamw0.1/acc/p}{$<$0.001}
\pndef{e13d/cifar100-20t/lwf/shared/adaml21e-5-vs-adamw0.1/acc/wins}{0/5}
\pndef{e13d/cifar100-20t/lwf/shared/adaml21e-5-vs-adamw0.1/probe/ci}{[$-$1.0, $-$0.5]}
\pndef{e13d/cifar100-20t/lwf/shared/adaml21e-5-vs-adamw0.1/probe/diff}{$-$0.7}
\pndef{e13d/cifar100-20t/lwf/shared/adaml21e-5-vs-adamw0.1/probe/hw}{0.3}
\pndef{e13d/cifar100-20t/lwf/shared/adaml21e-5-vs-adamw0.1/probe/n}{5}
\pndef{e13d/cifar100-20t/lwf/shared/adaml21e-5-vs-adamw0.1/probe/p}{0.002}
\pndef{e13d/cifar100-20t/lwf/shared/adaml21e-5-vs-adamw0.1/probe/wins}{0/5}
\pndef{e13d/cifar100-20t/lwf/shared/adaml21e-5-vs-adamw1e-2/acc/ci}{[$-$8.3, $-$5.2]}
\pndef{e13d/cifar100-20t/lwf/shared/adaml21e-5-vs-adamw1e-2/acc/diff}{$-$6.8}
\pndef{e13d/cifar100-20t/lwf/shared/adaml21e-5-vs-adamw1e-2/acc/hw}{1.5}
\pndef{e13d/cifar100-20t/lwf/shared/adaml21e-5-vs-adamw1e-2/acc/n}{5}
\pndef{e13d/cifar100-20t/lwf/shared/adaml21e-5-vs-adamw1e-2/acc/p}{$<$0.001}
\pndef{e13d/cifar100-20t/lwf/shared/adaml21e-5-vs-adamw1e-2/acc/wins}{0/5}
\pndef{e13d/cifar100-20t/lwf/shared/adaml21e-5-vs-adamw1e-2/probe/ci}{[$-$1.2, $-$0.4]}
\pndef{e13d/cifar100-20t/lwf/shared/adaml21e-5-vs-adamw1e-2/probe/diff}{$-$0.8}
\pndef{e13d/cifar100-20t/lwf/shared/adaml21e-5-vs-adamw1e-2/probe/hw}{0.4}
\pndef{e13d/cifar100-20t/lwf/shared/adaml21e-5-vs-adamw1e-2/probe/n}{5}
\pndef{e13d/cifar100-20t/lwf/shared/adaml21e-5-vs-adamw1e-2/probe/p}{0.005}
\pndef{e13d/cifar100-20t/lwf/shared/adaml21e-5-vs-adamw1e-2/probe/wins}{0/5}
\pndef{e13d/cifar100-20t/lwf/shared/adaml21e-5-vs-adamw1e-3/acc/ci}{[$-$9.1, $-$5.7]}
\pndef{e13d/cifar100-20t/lwf/shared/adaml21e-5-vs-adamw1e-3/acc/diff}{$-$7.4}
\pndef{e13d/cifar100-20t/lwf/shared/adaml21e-5-vs-adamw1e-3/acc/hw}{1.7}
\pndef{e13d/cifar100-20t/lwf/shared/adaml21e-5-vs-adamw1e-3/acc/n}{5}
\pndef{e13d/cifar100-20t/lwf/shared/adaml21e-5-vs-adamw1e-3/acc/p}{$<$0.001}
\pndef{e13d/cifar100-20t/lwf/shared/adaml21e-5-vs-adamw1e-3/acc/wins}{0/5}
\pndef{e13d/cifar100-20t/lwf/shared/adaml21e-5-vs-adamw1e-3/probe/ci}{[$-$1.3, $-$0.4]}
\pndef{e13d/cifar100-20t/lwf/shared/adaml21e-5-vs-adamw1e-3/probe/diff}{$-$0.9}
\pndef{e13d/cifar100-20t/lwf/shared/adaml21e-5-vs-adamw1e-3/probe/hw}{0.4}
\pndef{e13d/cifar100-20t/lwf/shared/adaml21e-5-vs-adamw1e-3/probe/n}{5}
\pndef{e13d/cifar100-20t/lwf/shared/adaml21e-5-vs-adamw1e-3/probe/p}{0.005}
\pndef{e13d/cifar100-20t/lwf/shared/adaml21e-5-vs-adamw1e-3/probe/wins}{0/5}
\pndef{e13d/cifar100-20t/lwf/shared/adaml21e-5-vs-adamw1e-4/acc/ci}{[$-$8.0, $-$6.5]}
\pndef{e13d/cifar100-20t/lwf/shared/adaml21e-5-vs-adamw1e-4/acc/diff}{$-$7.2}
\pndef{e13d/cifar100-20t/lwf/shared/adaml21e-5-vs-adamw1e-4/acc/hw}{0.8}
\pndef{e13d/cifar100-20t/lwf/shared/adaml21e-5-vs-adamw1e-4/acc/n}{5}
\pndef{e13d/cifar100-20t/lwf/shared/adaml21e-5-vs-adamw1e-4/acc/p}{$<$0.001}
\pndef{e13d/cifar100-20t/lwf/shared/adaml21e-5-vs-adamw1e-4/acc/wins}{0/5}
\pndef{e13d/cifar100-20t/lwf/shared/adaml21e-5-vs-adamw1e-4/probe/ci}{[$-$1.2, $-$0.5]}
\pndef{e13d/cifar100-20t/lwf/shared/adaml21e-5-vs-adamw1e-4/probe/diff}{$-$0.8}
\pndef{e13d/cifar100-20t/lwf/shared/adaml21e-5-vs-adamw1e-4/probe/hw}{0.4}
\pndef{e13d/cifar100-20t/lwf/shared/adaml21e-5-vs-adamw1e-4/probe/n}{5}
\pndef{e13d/cifar100-20t/lwf/shared/adaml21e-5-vs-adamw1e-4/probe/p}{0.003}
\pndef{e13d/cifar100-20t/lwf/shared/adaml21e-5-vs-adamw1e-4/probe/wins}{0/5}
\pndef{e13d/cifar100-20t/lwf/shared/adaml21e-5-vs-sgd1e-4/acc/ci}{[$-$9.6, $-$6.9]}
\pndef{e13d/cifar100-20t/lwf/shared/adaml21e-5-vs-sgd1e-4/acc/diff}{$-$8.2}
\pndef{e13d/cifar100-20t/lwf/shared/adaml21e-5-vs-sgd1e-4/acc/hw}{1.4}
\pndef{e13d/cifar100-20t/lwf/shared/adaml21e-5-vs-sgd1e-4/acc/n}{5}
\pndef{e13d/cifar100-20t/lwf/shared/adaml21e-5-vs-sgd1e-4/acc/p}{$<$0.001}
\pndef{e13d/cifar100-20t/lwf/shared/adaml21e-5-vs-sgd1e-4/acc/wins}{0/5}
\pndef{e13d/cifar100-20t/lwf/shared/adaml21e-5-vs-sgd1e-4/probe/ci}{[$+$0.4, $+$2.7]}
\pndef{e13d/cifar100-20t/lwf/shared/adaml21e-5-vs-sgd1e-4/probe/diff}{$+$1.5}
\pndef{e13d/cifar100-20t/lwf/shared/adaml21e-5-vs-sgd1e-4/probe/hw}{1.1}
\pndef{e13d/cifar100-20t/lwf/shared/adaml21e-5-vs-sgd1e-4/probe/n}{5}
\pndef{e13d/cifar100-20t/lwf/shared/adaml21e-5-vs-sgd1e-4/probe/p}{0.019}
\pndef{e13d/cifar100-20t/lwf/shared/adaml21e-5-vs-sgd1e-4/probe/wins}{5/5}
\pndef{e13d/cifar100-20t/lwf/shared/adaml23e-5-vs-adam0/acc/ci}{[$-$12.5, $-$7.3]}
\pndef{e13d/cifar100-20t/lwf/shared/adaml23e-5-vs-adam0/acc/diff}{$-$9.9}
\pndef{e13d/cifar100-20t/lwf/shared/adaml23e-5-vs-adam0/acc/hw}{2.6}
\pndef{e13d/cifar100-20t/lwf/shared/adaml23e-5-vs-adam0/acc/n}{5}
\pndef{e13d/cifar100-20t/lwf/shared/adaml23e-5-vs-adam0/acc/p}{$<$0.001}
\pndef{e13d/cifar100-20t/lwf/shared/adaml23e-5-vs-adam0/acc/wins}{0/5}
\pndef{e13d/cifar100-20t/lwf/shared/adaml23e-5-vs-adam0/probe/ci}{[$-$2.8, $-$0.9]}
\pndef{e13d/cifar100-20t/lwf/shared/adaml23e-5-vs-adam0/probe/diff}{$-$1.9}
\pndef{e13d/cifar100-20t/lwf/shared/adaml23e-5-vs-adam0/probe/hw}{0.9}
\pndef{e13d/cifar100-20t/lwf/shared/adaml23e-5-vs-adam0/probe/n}{5}
\pndef{e13d/cifar100-20t/lwf/shared/adaml23e-5-vs-adam0/probe/p}{0.005}
\pndef{e13d/cifar100-20t/lwf/shared/adaml23e-5-vs-adam0/probe/wins}{0/5}
\pndef{e13d/cifar100-20t/lwf/shared/adaml23e-5-vs-adaml21e-3/acc/ci}{[$+$32.8, $+$39.5]}
\pndef{e13d/cifar100-20t/lwf/shared/adaml23e-5-vs-adaml21e-3/acc/diff}{$+$36.1}
\pndef{e13d/cifar100-20t/lwf/shared/adaml23e-5-vs-adaml21e-3/acc/hw}{3.3}
\pndef{e13d/cifar100-20t/lwf/shared/adaml23e-5-vs-adaml21e-3/acc/n}{5}
\pndef{e13d/cifar100-20t/lwf/shared/adaml23e-5-vs-adaml21e-3/acc/p}{$<$0.001}
\pndef{e13d/cifar100-20t/lwf/shared/adaml23e-5-vs-adaml21e-3/acc/wins}{5/5}
\pndef{e13d/cifar100-20t/lwf/shared/adaml23e-5-vs-adaml21e-3/probe/ci}{[$+$19.3, $+$23.8]}
\pndef{e13d/cifar100-20t/lwf/shared/adaml23e-5-vs-adaml21e-3/probe/diff}{$+$21.5}
\pndef{e13d/cifar100-20t/lwf/shared/adaml23e-5-vs-adaml21e-3/probe/hw}{2.2}
\pndef{e13d/cifar100-20t/lwf/shared/adaml23e-5-vs-adaml21e-3/probe/n}{5}
\pndef{e13d/cifar100-20t/lwf/shared/adaml23e-5-vs-adaml21e-3/probe/p}{$<$0.001}
\pndef{e13d/cifar100-20t/lwf/shared/adaml23e-5-vs-adaml21e-3/probe/wins}{5/5}
\pndef{e13d/cifar100-20t/lwf/shared/adaml23e-5-vs-adaml21e-4/acc/ci}{[$+$5.6, $+$8.5]}
\pndef{e13d/cifar100-20t/lwf/shared/adaml23e-5-vs-adaml21e-4/acc/diff}{$+$7.1}
\pndef{e13d/cifar100-20t/lwf/shared/adaml23e-5-vs-adaml21e-4/acc/hw}{1.5}
\pndef{e13d/cifar100-20t/lwf/shared/adaml23e-5-vs-adaml21e-4/acc/n}{5}
\pndef{e13d/cifar100-20t/lwf/shared/adaml23e-5-vs-adaml21e-4/acc/p}{$<$0.001}
\pndef{e13d/cifar100-20t/lwf/shared/adaml23e-5-vs-adaml21e-4/acc/wins}{5/5}
\pndef{e13d/cifar100-20t/lwf/shared/adaml23e-5-vs-adaml21e-4/probe/ci}{[$+$0.7, $+$2.3]}
\pndef{e13d/cifar100-20t/lwf/shared/adaml23e-5-vs-adaml21e-4/probe/diff}{$+$1.5}
\pndef{e13d/cifar100-20t/lwf/shared/adaml23e-5-vs-adaml21e-4/probe/hw}{0.8}
\pndef{e13d/cifar100-20t/lwf/shared/adaml23e-5-vs-adaml21e-4/probe/n}{5}
\pndef{e13d/cifar100-20t/lwf/shared/adaml23e-5-vs-adaml21e-4/probe/p}{0.006}
\pndef{e13d/cifar100-20t/lwf/shared/adaml23e-5-vs-adaml21e-4/probe/wins}{5/5}
\pndef{e13d/cifar100-20t/lwf/shared/adaml23e-5-vs-adaml21e-5/acc/ci}{[$-$6.2, $+$0.4]}
\pndef{e13d/cifar100-20t/lwf/shared/adaml23e-5-vs-adaml21e-5/acc/diff}{$-$2.9}
\pndef{e13d/cifar100-20t/lwf/shared/adaml23e-5-vs-adaml21e-5/acc/hw}{3.3}
\pndef{e13d/cifar100-20t/lwf/shared/adaml23e-5-vs-adaml21e-5/acc/n}{5}
\pndef{e13d/cifar100-20t/lwf/shared/adaml23e-5-vs-adaml21e-5/acc/p}{0.071}
\pndef{e13d/cifar100-20t/lwf/shared/adaml23e-5-vs-adaml21e-5/acc/wins}{0/5}
\pndef{e13d/cifar100-20t/lwf/shared/adaml23e-5-vs-adaml21e-5/probe/ci}{[$-$1.8, $+$0.1]}
\pndef{e13d/cifar100-20t/lwf/shared/adaml23e-5-vs-adaml21e-5/probe/diff}{$-$0.9}
\pndef{e13d/cifar100-20t/lwf/shared/adaml23e-5-vs-adaml21e-5/probe/hw}{1.0}
\pndef{e13d/cifar100-20t/lwf/shared/adaml23e-5-vs-adaml21e-5/probe/n}{5}
\pndef{e13d/cifar100-20t/lwf/shared/adaml23e-5-vs-adaml21e-5/probe/p}{0.065}
\pndef{e13d/cifar100-20t/lwf/shared/adaml23e-5-vs-adaml21e-5/probe/wins}{1/5}
\pndef{e13d/cifar100-20t/lwf/shared/adaml23e-5-vs-adaml25e-4/acc/ci}{[$+$30.9, $+$35.1]}
\pndef{e13d/cifar100-20t/lwf/shared/adaml23e-5-vs-adaml25e-4/acc/diff}{$+$33.0}
\pndef{e13d/cifar100-20t/lwf/shared/adaml23e-5-vs-adaml25e-4/acc/hw}{2.1}
\pndef{e13d/cifar100-20t/lwf/shared/adaml23e-5-vs-adaml25e-4/acc/n}{5}
\pndef{e13d/cifar100-20t/lwf/shared/adaml23e-5-vs-adaml25e-4/acc/p}{$<$0.001}
\pndef{e13d/cifar100-20t/lwf/shared/adaml23e-5-vs-adaml25e-4/acc/wins}{5/5}
\pndef{e13d/cifar100-20t/lwf/shared/adaml23e-5-vs-adaml25e-4/probe/ci}{[$+$11.5, $+$19.3]}
\pndef{e13d/cifar100-20t/lwf/shared/adaml23e-5-vs-adaml25e-4/probe/diff}{$+$15.4}
\pndef{e13d/cifar100-20t/lwf/shared/adaml23e-5-vs-adaml25e-4/probe/hw}{3.9}
\pndef{e13d/cifar100-20t/lwf/shared/adaml23e-5-vs-adaml25e-4/probe/n}{5}
\pndef{e13d/cifar100-20t/lwf/shared/adaml23e-5-vs-adaml25e-4/probe/p}{$<$0.001}
\pndef{e13d/cifar100-20t/lwf/shared/adaml23e-5-vs-adaml25e-4/probe/wins}{5/5}
\pndef{e13d/cifar100-20t/lwf/shared/adaml23e-5-vs-adamw0.05/acc/ci}{[$-$11.3, $-$6.7]}
\pndef{e13d/cifar100-20t/lwf/shared/adaml23e-5-vs-adamw0.05/acc/diff}{$-$9.0}
\pndef{e13d/cifar100-20t/lwf/shared/adaml23e-5-vs-adamw0.05/acc/hw}{2.3}
\pndef{e13d/cifar100-20t/lwf/shared/adaml23e-5-vs-adamw0.05/acc/n}{5}
\pndef{e13d/cifar100-20t/lwf/shared/adaml23e-5-vs-adamw0.05/acc/p}{$<$0.001}
\pndef{e13d/cifar100-20t/lwf/shared/adaml23e-5-vs-adamw0.05/acc/wins}{0/5}
\pndef{e13d/cifar100-20t/lwf/shared/adaml23e-5-vs-adamw0.05/probe/ci}{[$-$2.8, $-$0.5]}
\pndef{e13d/cifar100-20t/lwf/shared/adaml23e-5-vs-adamw0.05/probe/diff}{$-$1.6}
\pndef{e13d/cifar100-20t/lwf/shared/adaml23e-5-vs-adamw0.05/probe/hw}{1.1}
\pndef{e13d/cifar100-20t/lwf/shared/adaml23e-5-vs-adamw0.05/probe/n}{5}
\pndef{e13d/cifar100-20t/lwf/shared/adaml23e-5-vs-adamw0.05/probe/p}{0.016}
\pndef{e13d/cifar100-20t/lwf/shared/adaml23e-5-vs-adamw0.05/probe/wins}{0/5}
\pndef{e13d/cifar100-20t/lwf/shared/adaml23e-5-vs-adamw0.1/acc/ci}{[$-$10.9, $-$5.9]}
\pndef{e13d/cifar100-20t/lwf/shared/adaml23e-5-vs-adamw0.1/acc/diff}{$-$8.4}
\pndef{e13d/cifar100-20t/lwf/shared/adaml23e-5-vs-adamw0.1/acc/hw}{2.5}
\pndef{e13d/cifar100-20t/lwf/shared/adaml23e-5-vs-adamw0.1/acc/n}{5}
\pndef{e13d/cifar100-20t/lwf/shared/adaml23e-5-vs-adamw0.1/acc/p}{$<$0.001}
\pndef{e13d/cifar100-20t/lwf/shared/adaml23e-5-vs-adamw0.1/acc/wins}{0/5}
\pndef{e13d/cifar100-20t/lwf/shared/adaml23e-5-vs-adamw0.1/probe/ci}{[$-$2.4, $-$0.8]}
\pndef{e13d/cifar100-20t/lwf/shared/adaml23e-5-vs-adamw0.1/probe/diff}{$-$1.6}
\pndef{e13d/cifar100-20t/lwf/shared/adaml23e-5-vs-adamw0.1/probe/hw}{0.8}
\pndef{e13d/cifar100-20t/lwf/shared/adaml23e-5-vs-adamw0.1/probe/n}{5}
\pndef{e13d/cifar100-20t/lwf/shared/adaml23e-5-vs-adamw0.1/probe/p}{0.006}
\pndef{e13d/cifar100-20t/lwf/shared/adaml23e-5-vs-adamw0.1/probe/wins}{0/5}
\pndef{e13d/cifar100-20t/lwf/shared/adaml23e-5-vs-adamw1e-2/acc/ci}{[$-$12.0, $-$7.3]}
\pndef{e13d/cifar100-20t/lwf/shared/adaml23e-5-vs-adamw1e-2/acc/diff}{$-$9.7}
\pndef{e13d/cifar100-20t/lwf/shared/adaml23e-5-vs-adamw1e-2/acc/hw}{2.4}
\pndef{e13d/cifar100-20t/lwf/shared/adaml23e-5-vs-adamw1e-2/acc/n}{5}
\pndef{e13d/cifar100-20t/lwf/shared/adaml23e-5-vs-adamw1e-2/acc/p}{$<$0.001}
\pndef{e13d/cifar100-20t/lwf/shared/adaml23e-5-vs-adamw1e-2/acc/wins}{0/5}
\pndef{e13d/cifar100-20t/lwf/shared/adaml23e-5-vs-adamw1e-2/probe/ci}{[$-$2.6, $-$0.7]}
\pndef{e13d/cifar100-20t/lwf/shared/adaml23e-5-vs-adamw1e-2/probe/diff}{$-$1.7}
\pndef{e13d/cifar100-20t/lwf/shared/adaml23e-5-vs-adamw1e-2/probe/hw}{0.9}
\pndef{e13d/cifar100-20t/lwf/shared/adaml23e-5-vs-adamw1e-2/probe/n}{5}
\pndef{e13d/cifar100-20t/lwf/shared/adaml23e-5-vs-adamw1e-2/probe/p}{0.008}
\pndef{e13d/cifar100-20t/lwf/shared/adaml23e-5-vs-adamw1e-2/probe/wins}{0/5}
\pndef{e13d/cifar100-20t/lwf/shared/adaml23e-5-vs-adamw1e-3/acc/ci}{[$-$12.1, $-$8.5]}
\pndef{e13d/cifar100-20t/lwf/shared/adaml23e-5-vs-adamw1e-3/acc/diff}{$-$10.3}
\pndef{e13d/cifar100-20t/lwf/shared/adaml23e-5-vs-adamw1e-3/acc/hw}{1.8}
\pndef{e13d/cifar100-20t/lwf/shared/adaml23e-5-vs-adamw1e-3/acc/n}{5}
\pndef{e13d/cifar100-20t/lwf/shared/adaml23e-5-vs-adamw1e-3/acc/p}{$<$0.001}
\pndef{e13d/cifar100-20t/lwf/shared/adaml23e-5-vs-adamw1e-3/acc/wins}{0/5}
\pndef{e13d/cifar100-20t/lwf/shared/adaml23e-5-vs-adamw1e-3/probe/ci}{[$-$3.1, $-$0.4]}
\pndef{e13d/cifar100-20t/lwf/shared/adaml23e-5-vs-adamw1e-3/probe/diff}{$-$1.7}
\pndef{e13d/cifar100-20t/lwf/shared/adaml23e-5-vs-adamw1e-3/probe/hw}{1.4}
\pndef{e13d/cifar100-20t/lwf/shared/adaml23e-5-vs-adamw1e-3/probe/n}{5}
\pndef{e13d/cifar100-20t/lwf/shared/adaml23e-5-vs-adamw1e-3/probe/p}{0.025}
\pndef{e13d/cifar100-20t/lwf/shared/adaml23e-5-vs-adamw1e-3/probe/wins}{0/5}
\pndef{e13d/cifar100-20t/lwf/shared/adaml23e-5-vs-adamw1e-4/acc/ci}{[$-$13.0, $-$7.3]}
\pndef{e13d/cifar100-20t/lwf/shared/adaml23e-5-vs-adamw1e-4/acc/diff}{$-$10.2}
\pndef{e13d/cifar100-20t/lwf/shared/adaml23e-5-vs-adamw1e-4/acc/hw}{2.8}
\pndef{e13d/cifar100-20t/lwf/shared/adaml23e-5-vs-adamw1e-4/acc/n}{5}
\pndef{e13d/cifar100-20t/lwf/shared/adaml23e-5-vs-adamw1e-4/acc/p}{$<$0.001}
\pndef{e13d/cifar100-20t/lwf/shared/adaml23e-5-vs-adamw1e-4/acc/wins}{0/5}
\pndef{e13d/cifar100-20t/lwf/shared/adaml23e-5-vs-adamw1e-4/probe/ci}{[$-$2.8, $-$0.6]}
\pndef{e13d/cifar100-20t/lwf/shared/adaml23e-5-vs-adamw1e-4/probe/diff}{$-$1.7}
\pndef{e13d/cifar100-20t/lwf/shared/adaml23e-5-vs-adamw1e-4/probe/hw}{1.1}
\pndef{e13d/cifar100-20t/lwf/shared/adaml23e-5-vs-adamw1e-4/probe/n}{5}
\pndef{e13d/cifar100-20t/lwf/shared/adaml23e-5-vs-adamw1e-4/probe/p}{0.012}
\pndef{e13d/cifar100-20t/lwf/shared/adaml23e-5-vs-adamw1e-4/probe/wins}{0/5}
\pndef{e13d/cifar100-20t/lwf/shared/adaml23e-5-vs-sgd1e-4/acc/ci}{[$-$14.9, $-$7.4]}
\pndef{e13d/cifar100-20t/lwf/shared/adaml23e-5-vs-sgd1e-4/acc/diff}{$-$11.2}
\pndef{e13d/cifar100-20t/lwf/shared/adaml23e-5-vs-sgd1e-4/acc/hw}{3.8}
\pndef{e13d/cifar100-20t/lwf/shared/adaml23e-5-vs-sgd1e-4/acc/n}{5}
\pndef{e13d/cifar100-20t/lwf/shared/adaml23e-5-vs-sgd1e-4/acc/p}{0.001}
\pndef{e13d/cifar100-20t/lwf/shared/adaml23e-5-vs-sgd1e-4/acc/wins}{0/5}
\pndef{e13d/cifar100-20t/lwf/shared/adaml23e-5-vs-sgd1e-4/probe/ci}{[$-$0.9, $+$2.3]}
\pndef{e13d/cifar100-20t/lwf/shared/adaml23e-5-vs-sgd1e-4/probe/diff}{$+$0.7}
\pndef{e13d/cifar100-20t/lwf/shared/adaml23e-5-vs-sgd1e-4/probe/hw}{1.6}
\pndef{e13d/cifar100-20t/lwf/shared/adaml23e-5-vs-sgd1e-4/probe/n}{5}
\pndef{e13d/cifar100-20t/lwf/shared/adaml23e-5-vs-sgd1e-4/probe/p}{0.310}
\pndef{e13d/cifar100-20t/lwf/shared/adaml23e-5-vs-sgd1e-4/probe/wins}{3/5}
\pndef{e13d/cifar100-20t/lwf/shared/adaml25e-4-vs-adam0/acc/ci}{[$-$46.4, $-$39.5]}
\pndef{e13d/cifar100-20t/lwf/shared/adaml25e-4-vs-adam0/acc/diff}{$-$42.9}
\pndef{e13d/cifar100-20t/lwf/shared/adaml25e-4-vs-adam0/acc/hw}{3.5}
\pndef{e13d/cifar100-20t/lwf/shared/adaml25e-4-vs-adam0/acc/n}{5}
\pndef{e13d/cifar100-20t/lwf/shared/adaml25e-4-vs-adam0/acc/p}{$<$0.001}
\pndef{e13d/cifar100-20t/lwf/shared/adaml25e-4-vs-adam0/acc/wins}{0/5}
\pndef{e13d/cifar100-20t/lwf/shared/adaml25e-4-vs-adam0/probe/ci}{[$-$22.0, $-$12.6]}
\pndef{e13d/cifar100-20t/lwf/shared/adaml25e-4-vs-adam0/probe/diff}{$-$17.3}
\pndef{e13d/cifar100-20t/lwf/shared/adaml25e-4-vs-adam0/probe/hw}{4.7}
\pndef{e13d/cifar100-20t/lwf/shared/adaml25e-4-vs-adam0/probe/n}{5}
\pndef{e13d/cifar100-20t/lwf/shared/adaml25e-4-vs-adam0/probe/p}{$<$0.001}
\pndef{e13d/cifar100-20t/lwf/shared/adaml25e-4-vs-adam0/probe/wins}{0/5}
\pndef{e13d/cifar100-20t/lwf/shared/adaml25e-4-vs-adaml21e-3/acc/ci}{[$-$0.5, $+$6.8]}
\pndef{e13d/cifar100-20t/lwf/shared/adaml25e-4-vs-adaml21e-3/acc/diff}{$+$3.1}
\pndef{e13d/cifar100-20t/lwf/shared/adaml25e-4-vs-adaml21e-3/acc/hw}{3.7}
\pndef{e13d/cifar100-20t/lwf/shared/adaml25e-4-vs-adaml21e-3/acc/n}{5}
\pndef{e13d/cifar100-20t/lwf/shared/adaml25e-4-vs-adaml21e-3/acc/p}{0.077}
\pndef{e13d/cifar100-20t/lwf/shared/adaml25e-4-vs-adaml21e-3/acc/wins}{5/5}
\pndef{e13d/cifar100-20t/lwf/shared/adaml25e-4-vs-adaml21e-3/probe/ci}{[$+$4.1, $+$8.1]}
\pndef{e13d/cifar100-20t/lwf/shared/adaml25e-4-vs-adaml21e-3/probe/diff}{$+$6.1}
\pndef{e13d/cifar100-20t/lwf/shared/adaml25e-4-vs-adaml21e-3/probe/hw}{2.0}
\pndef{e13d/cifar100-20t/lwf/shared/adaml25e-4-vs-adaml21e-3/probe/n}{5}
\pndef{e13d/cifar100-20t/lwf/shared/adaml25e-4-vs-adaml21e-3/probe/p}{0.001}
\pndef{e13d/cifar100-20t/lwf/shared/adaml25e-4-vs-adaml21e-3/probe/wins}{5/5}
\pndef{e13d/cifar100-20t/lwf/shared/adaml25e-4-vs-adaml21e-4/acc/ci}{[$-$28.3, $-$23.5]}
\pndef{e13d/cifar100-20t/lwf/shared/adaml25e-4-vs-adaml21e-4/acc/diff}{$-$25.9}
\pndef{e13d/cifar100-20t/lwf/shared/adaml25e-4-vs-adaml21e-4/acc/hw}{2.4}
\pndef{e13d/cifar100-20t/lwf/shared/adaml25e-4-vs-adaml21e-4/acc/n}{5}
\pndef{e13d/cifar100-20t/lwf/shared/adaml25e-4-vs-adaml21e-4/acc/p}{$<$0.001}
\pndef{e13d/cifar100-20t/lwf/shared/adaml25e-4-vs-adaml21e-4/acc/wins}{0/5}
\pndef{e13d/cifar100-20t/lwf/shared/adaml25e-4-vs-adaml21e-4/probe/ci}{[$-$17.8, $-$10.0]}
\pndef{e13d/cifar100-20t/lwf/shared/adaml25e-4-vs-adaml21e-4/probe/diff}{$-$13.9}
\pndef{e13d/cifar100-20t/lwf/shared/adaml25e-4-vs-adaml21e-4/probe/hw}{3.9}
\pndef{e13d/cifar100-20t/lwf/shared/adaml25e-4-vs-adaml21e-4/probe/n}{5}
\pndef{e13d/cifar100-20t/lwf/shared/adaml25e-4-vs-adaml21e-4/probe/p}{$<$0.001}
\pndef{e13d/cifar100-20t/lwf/shared/adaml25e-4-vs-adaml21e-4/probe/wins}{0/5}
\pndef{e13d/cifar100-20t/lwf/shared/adaml25e-4-vs-adaml21e-5/acc/ci}{[$-$39.8, $-$32.1]}
\pndef{e13d/cifar100-20t/lwf/shared/adaml25e-4-vs-adaml21e-5/acc/diff}{$-$35.9}
\pndef{e13d/cifar100-20t/lwf/shared/adaml25e-4-vs-adaml21e-5/acc/hw}{3.8}
\pndef{e13d/cifar100-20t/lwf/shared/adaml25e-4-vs-adaml21e-5/acc/n}{5}
\pndef{e13d/cifar100-20t/lwf/shared/adaml25e-4-vs-adaml21e-5/acc/p}{$<$0.001}
\pndef{e13d/cifar100-20t/lwf/shared/adaml25e-4-vs-adaml21e-5/acc/wins}{0/5}
\pndef{e13d/cifar100-20t/lwf/shared/adaml25e-4-vs-adaml21e-5/probe/ci}{[$-$20.9, $-$11.7]}
\pndef{e13d/cifar100-20t/lwf/shared/adaml25e-4-vs-adaml21e-5/probe/diff}{$-$16.3}
\pndef{e13d/cifar100-20t/lwf/shared/adaml25e-4-vs-adaml21e-5/probe/hw}{4.6}
\pndef{e13d/cifar100-20t/lwf/shared/adaml25e-4-vs-adaml21e-5/probe/n}{5}
\pndef{e13d/cifar100-20t/lwf/shared/adaml25e-4-vs-adaml21e-5/probe/p}{$<$0.001}
\pndef{e13d/cifar100-20t/lwf/shared/adaml25e-4-vs-adaml21e-5/probe/wins}{0/5}
\pndef{e13d/cifar100-20t/lwf/shared/adaml25e-4-vs-adaml23e-5/acc/ci}{[$-$35.1, $-$30.9]}
\pndef{e13d/cifar100-20t/lwf/shared/adaml25e-4-vs-adaml23e-5/acc/diff}{$-$33.0}
\pndef{e13d/cifar100-20t/lwf/shared/adaml25e-4-vs-adaml23e-5/acc/hw}{2.1}
\pndef{e13d/cifar100-20t/lwf/shared/adaml25e-4-vs-adaml23e-5/acc/n}{5}
\pndef{e13d/cifar100-20t/lwf/shared/adaml25e-4-vs-adaml23e-5/acc/p}{$<$0.001}
\pndef{e13d/cifar100-20t/lwf/shared/adaml25e-4-vs-adaml23e-5/acc/wins}{0/5}
\pndef{e13d/cifar100-20t/lwf/shared/adaml25e-4-vs-adaml23e-5/probe/ci}{[$-$19.3, $-$11.5]}
\pndef{e13d/cifar100-20t/lwf/shared/adaml25e-4-vs-adaml23e-5/probe/diff}{$-$15.4}
\pndef{e13d/cifar100-20t/lwf/shared/adaml25e-4-vs-adaml23e-5/probe/hw}{3.9}
\pndef{e13d/cifar100-20t/lwf/shared/adaml25e-4-vs-adaml23e-5/probe/n}{5}
\pndef{e13d/cifar100-20t/lwf/shared/adaml25e-4-vs-adaml23e-5/probe/p}{$<$0.001}
\pndef{e13d/cifar100-20t/lwf/shared/adaml25e-4-vs-adaml23e-5/probe/wins}{0/5}
\pndef{e13d/cifar100-20t/lwf/shared/adaml25e-4-vs-adamw0.05/acc/ci}{[$-$45.3, $-$38.7]}
\pndef{e13d/cifar100-20t/lwf/shared/adaml25e-4-vs-adamw0.05/acc/diff}{$-$42.0}
\pndef{e13d/cifar100-20t/lwf/shared/adaml25e-4-vs-adamw0.05/acc/hw}{3.3}
\pndef{e13d/cifar100-20t/lwf/shared/adaml25e-4-vs-adamw0.05/acc/n}{5}
\pndef{e13d/cifar100-20t/lwf/shared/adaml25e-4-vs-adamw0.05/acc/p}{$<$0.001}
\pndef{e13d/cifar100-20t/lwf/shared/adaml25e-4-vs-adamw0.05/acc/wins}{0/5}
\pndef{e13d/cifar100-20t/lwf/shared/adaml25e-4-vs-adamw0.05/probe/ci}{[$-$21.9, $-$12.3]}
\pndef{e13d/cifar100-20t/lwf/shared/adaml25e-4-vs-adamw0.05/probe/diff}{$-$17.1}
\pndef{e13d/cifar100-20t/lwf/shared/adaml25e-4-vs-adamw0.05/probe/hw}{4.8}
\pndef{e13d/cifar100-20t/lwf/shared/adaml25e-4-vs-adamw0.05/probe/n}{5}
\pndef{e13d/cifar100-20t/lwf/shared/adaml25e-4-vs-adamw0.05/probe/p}{$<$0.001}
\pndef{e13d/cifar100-20t/lwf/shared/adaml25e-4-vs-adamw0.05/probe/wins}{0/5}
\pndef{e13d/cifar100-20t/lwf/shared/adaml25e-4-vs-adamw0.1/acc/ci}{[$-$44.4, $-$38.5]}
\pndef{e13d/cifar100-20t/lwf/shared/adaml25e-4-vs-adamw0.1/acc/diff}{$-$41.4}
\pndef{e13d/cifar100-20t/lwf/shared/adaml25e-4-vs-adamw0.1/acc/hw}{3.0}
\pndef{e13d/cifar100-20t/lwf/shared/adaml25e-4-vs-adamw0.1/acc/n}{5}
\pndef{e13d/cifar100-20t/lwf/shared/adaml25e-4-vs-adamw0.1/acc/p}{$<$0.001}
\pndef{e13d/cifar100-20t/lwf/shared/adaml25e-4-vs-adamw0.1/acc/wins}{0/5}
\pndef{e13d/cifar100-20t/lwf/shared/adaml25e-4-vs-adamw0.1/probe/ci}{[$-$21.6, $-$12.5]}
\pndef{e13d/cifar100-20t/lwf/shared/adaml25e-4-vs-adamw0.1/probe/diff}{$-$17.0}
\pndef{e13d/cifar100-20t/lwf/shared/adaml25e-4-vs-adamw0.1/probe/hw}{4.5}
\pndef{e13d/cifar100-20t/lwf/shared/adaml25e-4-vs-adamw0.1/probe/n}{5}
\pndef{e13d/cifar100-20t/lwf/shared/adaml25e-4-vs-adamw0.1/probe/p}{$<$0.001}
\pndef{e13d/cifar100-20t/lwf/shared/adaml25e-4-vs-adamw0.1/probe/wins}{0/5}
\pndef{e13d/cifar100-20t/lwf/shared/adaml25e-4-vs-adamw1e-2/acc/ci}{[$-$46.0, $-$39.3]}
\pndef{e13d/cifar100-20t/lwf/shared/adaml25e-4-vs-adamw1e-2/acc/diff}{$-$42.7}
\pndef{e13d/cifar100-20t/lwf/shared/adaml25e-4-vs-adamw1e-2/acc/hw}{3.4}
\pndef{e13d/cifar100-20t/lwf/shared/adaml25e-4-vs-adamw1e-2/acc/n}{5}
\pndef{e13d/cifar100-20t/lwf/shared/adaml25e-4-vs-adamw1e-2/acc/p}{$<$0.001}
\pndef{e13d/cifar100-20t/lwf/shared/adaml25e-4-vs-adamw1e-2/acc/wins}{0/5}
\pndef{e13d/cifar100-20t/lwf/shared/adaml25e-4-vs-adamw1e-2/probe/ci}{[$-$21.8, $-$12.4]}
\pndef{e13d/cifar100-20t/lwf/shared/adaml25e-4-vs-adamw1e-2/probe/diff}{$-$17.1}
\pndef{e13d/cifar100-20t/lwf/shared/adaml25e-4-vs-adamw1e-2/probe/hw}{4.7}
\pndef{e13d/cifar100-20t/lwf/shared/adaml25e-4-vs-adamw1e-2/probe/n}{5}
\pndef{e13d/cifar100-20t/lwf/shared/adaml25e-4-vs-adamw1e-2/probe/p}{$<$0.001}
\pndef{e13d/cifar100-20t/lwf/shared/adaml25e-4-vs-adamw1e-2/probe/wins}{0/5}
\pndef{e13d/cifar100-20t/lwf/shared/adaml25e-4-vs-adamw1e-3/acc/ci}{[$-$45.6, $-$41.0]}
\pndef{e13d/cifar100-20t/lwf/shared/adaml25e-4-vs-adamw1e-3/acc/diff}{$-$43.3}
\pndef{e13d/cifar100-20t/lwf/shared/adaml25e-4-vs-adamw1e-3/acc/hw}{2.3}
\pndef{e13d/cifar100-20t/lwf/shared/adaml25e-4-vs-adamw1e-3/acc/n}{5}
\pndef{e13d/cifar100-20t/lwf/shared/adaml25e-4-vs-adamw1e-3/acc/p}{$<$0.001}
\pndef{e13d/cifar100-20t/lwf/shared/adaml25e-4-vs-adamw1e-3/acc/wins}{0/5}
\pndef{e13d/cifar100-20t/lwf/shared/adaml25e-4-vs-adamw1e-3/probe/ci}{[$-$22.1, $-$12.2]}
\pndef{e13d/cifar100-20t/lwf/shared/adaml25e-4-vs-adamw1e-3/probe/diff}{$-$17.2}
\pndef{e13d/cifar100-20t/lwf/shared/adaml25e-4-vs-adamw1e-3/probe/hw}{5.0}
\pndef{e13d/cifar100-20t/lwf/shared/adaml25e-4-vs-adamw1e-3/probe/n}{5}
\pndef{e13d/cifar100-20t/lwf/shared/adaml25e-4-vs-adamw1e-3/probe/p}{$<$0.001}
\pndef{e13d/cifar100-20t/lwf/shared/adaml25e-4-vs-adamw1e-3/probe/wins}{0/5}
\pndef{e13d/cifar100-20t/lwf/shared/adaml25e-4-vs-adamw1e-4/acc/ci}{[$-$46.9, $-$39.5]}
\pndef{e13d/cifar100-20t/lwf/shared/adaml25e-4-vs-adamw1e-4/acc/diff}{$-$43.2}
\pndef{e13d/cifar100-20t/lwf/shared/adaml25e-4-vs-adamw1e-4/acc/hw}{3.7}
\pndef{e13d/cifar100-20t/lwf/shared/adaml25e-4-vs-adamw1e-4/acc/n}{5}
\pndef{e13d/cifar100-20t/lwf/shared/adaml25e-4-vs-adamw1e-4/acc/p}{$<$0.001}
\pndef{e13d/cifar100-20t/lwf/shared/adaml25e-4-vs-adamw1e-4/acc/wins}{0/5}
\pndef{e13d/cifar100-20t/lwf/shared/adaml25e-4-vs-adamw1e-4/probe/ci}{[$-$21.9, $-$12.2]}
\pndef{e13d/cifar100-20t/lwf/shared/adaml25e-4-vs-adamw1e-4/probe/diff}{$-$17.1}
\pndef{e13d/cifar100-20t/lwf/shared/adaml25e-4-vs-adamw1e-4/probe/hw}{4.8}
\pndef{e13d/cifar100-20t/lwf/shared/adaml25e-4-vs-adamw1e-4/probe/n}{5}
\pndef{e13d/cifar100-20t/lwf/shared/adaml25e-4-vs-adamw1e-4/probe/p}{$<$0.001}
\pndef{e13d/cifar100-20t/lwf/shared/adaml25e-4-vs-adamw1e-4/probe/wins}{0/5}
\pndef{e13d/cifar100-20t/lwf/shared/adaml25e-4-vs-sgd1e-4/acc/ci}{[$-$48.9, $-$39.4]}
\pndef{e13d/cifar100-20t/lwf/shared/adaml25e-4-vs-sgd1e-4/acc/diff}{$-$44.2}
\pndef{e13d/cifar100-20t/lwf/shared/adaml25e-4-vs-sgd1e-4/acc/hw}{4.8}
\pndef{e13d/cifar100-20t/lwf/shared/adaml25e-4-vs-sgd1e-4/acc/n}{5}
\pndef{e13d/cifar100-20t/lwf/shared/adaml25e-4-vs-sgd1e-4/acc/p}{$<$0.001}
\pndef{e13d/cifar100-20t/lwf/shared/adaml25e-4-vs-sgd1e-4/acc/wins}{0/5}
\pndef{e13d/cifar100-20t/lwf/shared/adaml25e-4-vs-sgd1e-4/probe/ci}{[$-$20.1, $-$9.4]}
\pndef{e13d/cifar100-20t/lwf/shared/adaml25e-4-vs-sgd1e-4/probe/diff}{$-$14.8}
\pndef{e13d/cifar100-20t/lwf/shared/adaml25e-4-vs-sgd1e-4/probe/hw}{5.4}
\pndef{e13d/cifar100-20t/lwf/shared/adaml25e-4-vs-sgd1e-4/probe/n}{5}
\pndef{e13d/cifar100-20t/lwf/shared/adaml25e-4-vs-sgd1e-4/probe/p}{0.002}
\pndef{e13d/cifar100-20t/lwf/shared/adaml25e-4-vs-sgd1e-4/probe/wins}{0/5}
\pndef{e13d/cifar100-20t/lwf/shared/adamw0.05-vs-adam0/acc/ci}{[$-$1.6, $-$0.2]}
\pndef{e13d/cifar100-20t/lwf/shared/adamw0.05-vs-adam0/acc/diff}{$-$0.9}
\pndef{e13d/cifar100-20t/lwf/shared/adamw0.05-vs-adam0/acc/hw}{0.7}
\pndef{e13d/cifar100-20t/lwf/shared/adamw0.05-vs-adam0/acc/n}{10}
\pndef{e13d/cifar100-20t/lwf/shared/adamw0.05-vs-adam0/acc/p}{0.015}
\pndef{e13d/cifar100-20t/lwf/shared/adamw0.05-vs-adam0/acc/wins}{2/10}
\pndef{e13d/cifar100-20t/lwf/shared/adamw0.05-vs-adam0/probe/ci}{[$-$0.5, $-$0.1]}
\pndef{e13d/cifar100-20t/lwf/shared/adamw0.05-vs-adam0/probe/diff}{$-$0.3}
\pndef{e13d/cifar100-20t/lwf/shared/adamw0.05-vs-adam0/probe/hw}{0.2}
\pndef{e13d/cifar100-20t/lwf/shared/adamw0.05-vs-adam0/probe/n}{10}
\pndef{e13d/cifar100-20t/lwf/shared/adamw0.05-vs-adam0/probe/p}{0.015}
\pndef{e13d/cifar100-20t/lwf/shared/adamw0.05-vs-adam0/probe/wins}{2/10}
\pndef{e13d/cifar100-20t/lwf/shared/adamw0.05-vs-adaml21e-3/acc/ci}{[$+$43.3, $+$46.9]}
\pndef{e13d/cifar100-20t/lwf/shared/adamw0.05-vs-adaml21e-3/acc/diff}{$+$45.1}
\pndef{e13d/cifar100-20t/lwf/shared/adamw0.05-vs-adaml21e-3/acc/hw}{1.8}
\pndef{e13d/cifar100-20t/lwf/shared/adamw0.05-vs-adaml21e-3/acc/n}{5}
\pndef{e13d/cifar100-20t/lwf/shared/adamw0.05-vs-adaml21e-3/acc/p}{$<$0.001}
\pndef{e13d/cifar100-20t/lwf/shared/adamw0.05-vs-adaml21e-3/acc/wins}{5/5}
\pndef{e13d/cifar100-20t/lwf/shared/adamw0.05-vs-adaml21e-3/probe/ci}{[$+$20.1, $+$26.2]}
\pndef{e13d/cifar100-20t/lwf/shared/adamw0.05-vs-adaml21e-3/probe/diff}{$+$23.2}
\pndef{e13d/cifar100-20t/lwf/shared/adamw0.05-vs-adaml21e-3/probe/hw}{3.1}
\pndef{e13d/cifar100-20t/lwf/shared/adamw0.05-vs-adaml21e-3/probe/n}{5}
\pndef{e13d/cifar100-20t/lwf/shared/adamw0.05-vs-adaml21e-3/probe/p}{$<$0.001}
\pndef{e13d/cifar100-20t/lwf/shared/adamw0.05-vs-adaml21e-3/probe/wins}{5/5}
\pndef{e13d/cifar100-20t/lwf/shared/adamw0.05-vs-adaml21e-4/acc/ci}{[$+$14.1, $+$17.7]}
\pndef{e13d/cifar100-20t/lwf/shared/adamw0.05-vs-adaml21e-4/acc/diff}{$+$15.9}
\pndef{e13d/cifar100-20t/lwf/shared/adamw0.05-vs-adaml21e-4/acc/hw}{1.8}
\pndef{e13d/cifar100-20t/lwf/shared/adamw0.05-vs-adaml21e-4/acc/n}{10}
\pndef{e13d/cifar100-20t/lwf/shared/adamw0.05-vs-adaml21e-4/acc/p}{$<$0.001}
\pndef{e13d/cifar100-20t/lwf/shared/adamw0.05-vs-adaml21e-4/acc/wins}{10/10}
\pndef{e13d/cifar100-20t/lwf/shared/adamw0.05-vs-adaml21e-4/probe/ci}{[$+$2.2, $+$3.7]}
\pndef{e13d/cifar100-20t/lwf/shared/adamw0.05-vs-adaml21e-4/probe/diff}{$+$3.0}
\pndef{e13d/cifar100-20t/lwf/shared/adamw0.05-vs-adaml21e-4/probe/hw}{0.7}
\pndef{e13d/cifar100-20t/lwf/shared/adamw0.05-vs-adaml21e-4/probe/n}{10}
\pndef{e13d/cifar100-20t/lwf/shared/adamw0.05-vs-adaml21e-4/probe/p}{$<$0.001}
\pndef{e13d/cifar100-20t/lwf/shared/adamw0.05-vs-adaml21e-4/probe/wins}{10/10}
\pndef{e13d/cifar100-20t/lwf/shared/adamw0.05-vs-adaml21e-5/acc/ci}{[$+$4.4, $+$7.7]}
\pndef{e13d/cifar100-20t/lwf/shared/adamw0.05-vs-adaml21e-5/acc/diff}{$+$6.1}
\pndef{e13d/cifar100-20t/lwf/shared/adamw0.05-vs-adaml21e-5/acc/hw}{1.7}
\pndef{e13d/cifar100-20t/lwf/shared/adamw0.05-vs-adaml21e-5/acc/n}{5}
\pndef{e13d/cifar100-20t/lwf/shared/adamw0.05-vs-adaml21e-5/acc/p}{$<$0.001}
\pndef{e13d/cifar100-20t/lwf/shared/adamw0.05-vs-adaml21e-5/acc/wins}{5/5}
\pndef{e13d/cifar100-20t/lwf/shared/adamw0.05-vs-adaml21e-5/probe/ci}{[$+$0.4, $+$1.2]}
\pndef{e13d/cifar100-20t/lwf/shared/adamw0.05-vs-adaml21e-5/probe/diff}{$+$0.8}
\pndef{e13d/cifar100-20t/lwf/shared/adamw0.05-vs-adaml21e-5/probe/hw}{0.4}
\pndef{e13d/cifar100-20t/lwf/shared/adamw0.05-vs-adaml21e-5/probe/n}{5}
\pndef{e13d/cifar100-20t/lwf/shared/adamw0.05-vs-adaml21e-5/probe/p}{0.006}
\pndef{e13d/cifar100-20t/lwf/shared/adamw0.05-vs-adaml21e-5/probe/wins}{5/5}
\pndef{e13d/cifar100-20t/lwf/shared/adamw0.05-vs-adaml23e-5/acc/ci}{[$+$6.7, $+$11.3]}
\pndef{e13d/cifar100-20t/lwf/shared/adamw0.05-vs-adaml23e-5/acc/diff}{$+$9.0}
\pndef{e13d/cifar100-20t/lwf/shared/adamw0.05-vs-adaml23e-5/acc/hw}{2.3}
\pndef{e13d/cifar100-20t/lwf/shared/adamw0.05-vs-adaml23e-5/acc/n}{5}
\pndef{e13d/cifar100-20t/lwf/shared/adamw0.05-vs-adaml23e-5/acc/p}{$<$0.001}
\pndef{e13d/cifar100-20t/lwf/shared/adamw0.05-vs-adaml23e-5/acc/wins}{5/5}
\pndef{e13d/cifar100-20t/lwf/shared/adamw0.05-vs-adaml23e-5/probe/ci}{[$+$0.5, $+$2.8]}
\pndef{e13d/cifar100-20t/lwf/shared/adamw0.05-vs-adaml23e-5/probe/diff}{$+$1.6}
\pndef{e13d/cifar100-20t/lwf/shared/adamw0.05-vs-adaml23e-5/probe/hw}{1.1}
\pndef{e13d/cifar100-20t/lwf/shared/adamw0.05-vs-adaml23e-5/probe/n}{5}
\pndef{e13d/cifar100-20t/lwf/shared/adamw0.05-vs-adaml23e-5/probe/p}{0.016}
\pndef{e13d/cifar100-20t/lwf/shared/adamw0.05-vs-adaml23e-5/probe/wins}{5/5}
\pndef{e13d/cifar100-20t/lwf/shared/adamw0.05-vs-adaml25e-4/acc/ci}{[$+$38.7, $+$45.3]}
\pndef{e13d/cifar100-20t/lwf/shared/adamw0.05-vs-adaml25e-4/acc/diff}{$+$42.0}
\pndef{e13d/cifar100-20t/lwf/shared/adamw0.05-vs-adaml25e-4/acc/hw}{3.3}
\pndef{e13d/cifar100-20t/lwf/shared/adamw0.05-vs-adaml25e-4/acc/n}{5}
\pndef{e13d/cifar100-20t/lwf/shared/adamw0.05-vs-adaml25e-4/acc/p}{$<$0.001}
\pndef{e13d/cifar100-20t/lwf/shared/adamw0.05-vs-adaml25e-4/acc/wins}{5/5}
\pndef{e13d/cifar100-20t/lwf/shared/adamw0.05-vs-adaml25e-4/probe/ci}{[$+$12.3, $+$21.9]}
\pndef{e13d/cifar100-20t/lwf/shared/adamw0.05-vs-adaml25e-4/probe/diff}{$+$17.1}
\pndef{e13d/cifar100-20t/lwf/shared/adamw0.05-vs-adaml25e-4/probe/hw}{4.8}
\pndef{e13d/cifar100-20t/lwf/shared/adamw0.05-vs-adaml25e-4/probe/n}{5}
\pndef{e13d/cifar100-20t/lwf/shared/adamw0.05-vs-adaml25e-4/probe/p}{$<$0.001}
\pndef{e13d/cifar100-20t/lwf/shared/adamw0.05-vs-adaml25e-4/probe/wins}{5/5}
\pndef{e13d/cifar100-20t/lwf/shared/adamw0.05-vs-adamw0.1/acc/ci}{[$-$1.5, $+$2.6]}
\pndef{e13d/cifar100-20t/lwf/shared/adamw0.05-vs-adamw0.1/acc/diff}{$+$0.6}
\pndef{e13d/cifar100-20t/lwf/shared/adamw0.05-vs-adamw0.1/acc/hw}{2.1}
\pndef{e13d/cifar100-20t/lwf/shared/adamw0.05-vs-adamw0.1/acc/n}{5}
\pndef{e13d/cifar100-20t/lwf/shared/adamw0.05-vs-adamw0.1/acc/p}{0.496}
\pndef{e13d/cifar100-20t/lwf/shared/adamw0.05-vs-adamw0.1/acc/wins}{3/5}
\pndef{e13d/cifar100-20t/lwf/shared/adamw0.05-vs-adamw0.1/probe/ci}{[$-$0.3, $+$0.4]}
\pndef{e13d/cifar100-20t/lwf/shared/adamw0.05-vs-adamw0.1/probe/diff}{0.0}
\pndef{e13d/cifar100-20t/lwf/shared/adamw0.05-vs-adamw0.1/probe/hw}{0.3}
\pndef{e13d/cifar100-20t/lwf/shared/adamw0.05-vs-adamw0.1/probe/n}{5}
\pndef{e13d/cifar100-20t/lwf/shared/adamw0.05-vs-adamw0.1/probe/p}{0.794}
\pndef{e13d/cifar100-20t/lwf/shared/adamw0.05-vs-adamw0.1/probe/wins}{3/5}
\pndef{e13d/cifar100-20t/lwf/shared/adamw0.05-vs-adamw1e-2/acc/ci}{[$-$2.5, $+$1.1]}
\pndef{e13d/cifar100-20t/lwf/shared/adamw0.05-vs-adamw1e-2/acc/diff}{$-$0.7}
\pndef{e13d/cifar100-20t/lwf/shared/adamw0.05-vs-adamw1e-2/acc/hw}{1.8}
\pndef{e13d/cifar100-20t/lwf/shared/adamw0.05-vs-adamw1e-2/acc/n}{5}
\pndef{e13d/cifar100-20t/lwf/shared/adamw0.05-vs-adamw1e-2/acc/p}{0.339}
\pndef{e13d/cifar100-20t/lwf/shared/adamw0.05-vs-adamw1e-2/acc/wins}{2/5}
\pndef{e13d/cifar100-20t/lwf/shared/adamw0.05-vs-adamw1e-2/probe/ci}{[$-$0.3, $+$0.3]}
\pndef{e13d/cifar100-20t/lwf/shared/adamw0.05-vs-adamw1e-2/probe/diff}{0.0}
\pndef{e13d/cifar100-20t/lwf/shared/adamw0.05-vs-adamw1e-2/probe/hw}{0.3}
\pndef{e13d/cifar100-20t/lwf/shared/adamw0.05-vs-adamw1e-2/probe/n}{5}
\pndef{e13d/cifar100-20t/lwf/shared/adamw0.05-vs-adamw1e-2/probe/p}{0.899}
\pndef{e13d/cifar100-20t/lwf/shared/adamw0.05-vs-adamw1e-2/probe/wins}{4/5}
\pndef{e13d/cifar100-20t/lwf/shared/adamw0.05-vs-adamw1e-3/acc/ci}{[$-$2.6, $-$0.1]}
\pndef{e13d/cifar100-20t/lwf/shared/adamw0.05-vs-adamw1e-3/acc/diff}{$-$1.3}
\pndef{e13d/cifar100-20t/lwf/shared/adamw0.05-vs-adamw1e-3/acc/hw}{1.3}
\pndef{e13d/cifar100-20t/lwf/shared/adamw0.05-vs-adamw1e-3/acc/n}{5}
\pndef{e13d/cifar100-20t/lwf/shared/adamw0.05-vs-adamw1e-3/acc/p}{0.044}
\pndef{e13d/cifar100-20t/lwf/shared/adamw0.05-vs-adamw1e-3/acc/wins}{1/5}
\pndef{e13d/cifar100-20t/lwf/shared/adamw0.05-vs-adamw1e-3/probe/ci}{[$-$0.5, $+$0.3]}
\pndef{e13d/cifar100-20t/lwf/shared/adamw0.05-vs-adamw1e-3/probe/diff}{$-$0.1}
\pndef{e13d/cifar100-20t/lwf/shared/adamw0.05-vs-adamw1e-3/probe/hw}{0.4}
\pndef{e13d/cifar100-20t/lwf/shared/adamw0.05-vs-adamw1e-3/probe/n}{5}
\pndef{e13d/cifar100-20t/lwf/shared/adamw0.05-vs-adamw1e-3/probe/p}{0.525}
\pndef{e13d/cifar100-20t/lwf/shared/adamw0.05-vs-adamw1e-3/probe/wins}{2/5}
\pndef{e13d/cifar100-20t/lwf/shared/adamw0.05-vs-adamw1e-4/acc/ci}{[$-$2.3, $-$0.1]}
\pndef{e13d/cifar100-20t/lwf/shared/adamw0.05-vs-adamw1e-4/acc/diff}{$-$1.2}
\pndef{e13d/cifar100-20t/lwf/shared/adamw0.05-vs-adamw1e-4/acc/hw}{1.1}
\pndef{e13d/cifar100-20t/lwf/shared/adamw0.05-vs-adamw1e-4/acc/n}{5}
\pndef{e13d/cifar100-20t/lwf/shared/adamw0.05-vs-adamw1e-4/acc/p}{0.041}
\pndef{e13d/cifar100-20t/lwf/shared/adamw0.05-vs-adamw1e-4/acc/wins}{0/5}
\pndef{e13d/cifar100-20t/lwf/shared/adamw0.05-vs-adamw1e-4/probe/ci}{[$-$0.3, $+$0.3]}
\pndef{e13d/cifar100-20t/lwf/shared/adamw0.05-vs-adamw1e-4/probe/diff}{0.0}
\pndef{e13d/cifar100-20t/lwf/shared/adamw0.05-vs-adamw1e-4/probe/hw}{0.3}
\pndef{e13d/cifar100-20t/lwf/shared/adamw0.05-vs-adamw1e-4/probe/n}{5}
\pndef{e13d/cifar100-20t/lwf/shared/adamw0.05-vs-adamw1e-4/probe/p}{0.724}
\pndef{e13d/cifar100-20t/lwf/shared/adamw0.05-vs-adamw1e-4/probe/wins}{2/5}
\pndef{e13d/cifar100-20t/lwf/shared/adamw0.05-vs-sgd1e-4/acc/ci}{[$-$4.6, $+$0.2]}
\pndef{e13d/cifar100-20t/lwf/shared/adamw0.05-vs-sgd1e-4/acc/diff}{$-$2.2}
\pndef{e13d/cifar100-20t/lwf/shared/adamw0.05-vs-sgd1e-4/acc/hw}{2.4}
\pndef{e13d/cifar100-20t/lwf/shared/adamw0.05-vs-sgd1e-4/acc/n}{5}
\pndef{e13d/cifar100-20t/lwf/shared/adamw0.05-vs-sgd1e-4/acc/p}{0.067}
\pndef{e13d/cifar100-20t/lwf/shared/adamw0.05-vs-sgd1e-4/acc/wins}{0/5}
\pndef{e13d/cifar100-20t/lwf/shared/adamw0.05-vs-sgd1e-4/probe/ci}{[$+$1.5, $+$3.1]}
\pndef{e13d/cifar100-20t/lwf/shared/adamw0.05-vs-sgd1e-4/probe/diff}{$+$2.3}
\pndef{e13d/cifar100-20t/lwf/shared/adamw0.05-vs-sgd1e-4/probe/hw}{0.8}
\pndef{e13d/cifar100-20t/lwf/shared/adamw0.05-vs-sgd1e-4/probe/n}{5}
\pndef{e13d/cifar100-20t/lwf/shared/adamw0.05-vs-sgd1e-4/probe/p}{0.001}
\pndef{e13d/cifar100-20t/lwf/shared/adamw0.05-vs-sgd1e-4/probe/wins}{5/5}
\pndef{e13d/cifar100-20t/lwf/shared/adamw0.1-vs-adam0/acc/ci}{[$-$2.7, $-$0.2]}
\pndef{e13d/cifar100-20t/lwf/shared/adamw0.1-vs-adam0/acc/diff}{$-$1.5}
\pndef{e13d/cifar100-20t/lwf/shared/adamw0.1-vs-adam0/acc/hw}{1.2}
\pndef{e13d/cifar100-20t/lwf/shared/adamw0.1-vs-adam0/acc/n}{5}
\pndef{e13d/cifar100-20t/lwf/shared/adamw0.1-vs-adam0/acc/p}{0.029}
\pndef{e13d/cifar100-20t/lwf/shared/adamw0.1-vs-adam0/acc/wins}{0/5}
\pndef{e13d/cifar100-20t/lwf/shared/adamw0.1-vs-adam0/probe/ci}{[$-$0.5, $-$0.1]}
\pndef{e13d/cifar100-20t/lwf/shared/adamw0.1-vs-adam0/probe/diff}{$-$0.3}
\pndef{e13d/cifar100-20t/lwf/shared/adamw0.1-vs-adam0/probe/hw}{0.2}
\pndef{e13d/cifar100-20t/lwf/shared/adamw0.1-vs-adam0/probe/n}{5}
\pndef{e13d/cifar100-20t/lwf/shared/adamw0.1-vs-adam0/probe/p}{0.018}
\pndef{e13d/cifar100-20t/lwf/shared/adamw0.1-vs-adam0/probe/wins}{0/5}
\pndef{e13d/cifar100-20t/lwf/shared/adamw0.1-vs-adaml21e-3/acc/ci}{[$+$43.2, $+$45.9]}
\pndef{e13d/cifar100-20t/lwf/shared/adamw0.1-vs-adaml21e-3/acc/diff}{$+$44.6}
\pndef{e13d/cifar100-20t/lwf/shared/adamw0.1-vs-adaml21e-3/acc/hw}{1.4}
\pndef{e13d/cifar100-20t/lwf/shared/adamw0.1-vs-adaml21e-3/acc/n}{5}
\pndef{e13d/cifar100-20t/lwf/shared/adamw0.1-vs-adaml21e-3/acc/p}{$<$0.001}
\pndef{e13d/cifar100-20t/lwf/shared/adamw0.1-vs-adaml21e-3/acc/wins}{5/5}
\pndef{e13d/cifar100-20t/lwf/shared/adamw0.1-vs-adaml21e-3/probe/ci}{[$+$20.3, $+$26.0]}
\pndef{e13d/cifar100-20t/lwf/shared/adamw0.1-vs-adaml21e-3/probe/diff}{$+$23.1}
\pndef{e13d/cifar100-20t/lwf/shared/adamw0.1-vs-adaml21e-3/probe/hw}{2.8}
\pndef{e13d/cifar100-20t/lwf/shared/adamw0.1-vs-adaml21e-3/probe/n}{5}
\pndef{e13d/cifar100-20t/lwf/shared/adamw0.1-vs-adaml21e-3/probe/p}{$<$0.001}
\pndef{e13d/cifar100-20t/lwf/shared/adamw0.1-vs-adaml21e-3/probe/wins}{5/5}
\pndef{e13d/cifar100-20t/lwf/shared/adamw0.1-vs-adaml21e-4/acc/ci}{[$+$11.9, $+$19.1]}
\pndef{e13d/cifar100-20t/lwf/shared/adamw0.1-vs-adaml21e-4/acc/diff}{$+$15.5}
\pndef{e13d/cifar100-20t/lwf/shared/adamw0.1-vs-adaml21e-4/acc/hw}{3.6}
\pndef{e13d/cifar100-20t/lwf/shared/adamw0.1-vs-adaml21e-4/acc/n}{5}
\pndef{e13d/cifar100-20t/lwf/shared/adamw0.1-vs-adaml21e-4/acc/p}{$<$0.001}
\pndef{e13d/cifar100-20t/lwf/shared/adamw0.1-vs-adaml21e-4/acc/wins}{5/5}
\pndef{e13d/cifar100-20t/lwf/shared/adamw0.1-vs-adaml21e-4/probe/ci}{[$+$2.4, $+$3.9]}
\pndef{e13d/cifar100-20t/lwf/shared/adamw0.1-vs-adaml21e-4/probe/diff}{$+$3.1}
\pndef{e13d/cifar100-20t/lwf/shared/adamw0.1-vs-adaml21e-4/probe/hw}{0.8}
\pndef{e13d/cifar100-20t/lwf/shared/adamw0.1-vs-adaml21e-4/probe/n}{5}
\pndef{e13d/cifar100-20t/lwf/shared/adamw0.1-vs-adaml21e-4/probe/p}{$<$0.001}
\pndef{e13d/cifar100-20t/lwf/shared/adamw0.1-vs-adaml21e-4/probe/wins}{5/5}
\pndef{e13d/cifar100-20t/lwf/shared/adamw0.1-vs-adaml21e-5/acc/ci}{[$+$4.1, $+$6.9]}
\pndef{e13d/cifar100-20t/lwf/shared/adamw0.1-vs-adaml21e-5/acc/diff}{$+$5.5}
\pndef{e13d/cifar100-20t/lwf/shared/adamw0.1-vs-adaml21e-5/acc/hw}{1.4}
\pndef{e13d/cifar100-20t/lwf/shared/adamw0.1-vs-adaml21e-5/acc/n}{5}
\pndef{e13d/cifar100-20t/lwf/shared/adamw0.1-vs-adaml21e-5/acc/p}{$<$0.001}
\pndef{e13d/cifar100-20t/lwf/shared/adamw0.1-vs-adaml21e-5/acc/wins}{5/5}
\pndef{e13d/cifar100-20t/lwf/shared/adamw0.1-vs-adaml21e-5/probe/ci}{[$+$0.5, $+$1.0]}
\pndef{e13d/cifar100-20t/lwf/shared/adamw0.1-vs-adaml21e-5/probe/diff}{$+$0.7}
\pndef{e13d/cifar100-20t/lwf/shared/adamw0.1-vs-adaml21e-5/probe/hw}{0.3}
\pndef{e13d/cifar100-20t/lwf/shared/adamw0.1-vs-adaml21e-5/probe/n}{5}
\pndef{e13d/cifar100-20t/lwf/shared/adamw0.1-vs-adaml21e-5/probe/p}{0.002}
\pndef{e13d/cifar100-20t/lwf/shared/adamw0.1-vs-adaml21e-5/probe/wins}{5/5}
\pndef{e13d/cifar100-20t/lwf/shared/adamw0.1-vs-adaml23e-5/acc/ci}{[$+$5.9, $+$10.9]}
\pndef{e13d/cifar100-20t/lwf/shared/adamw0.1-vs-adaml23e-5/acc/diff}{$+$8.4}
\pndef{e13d/cifar100-20t/lwf/shared/adamw0.1-vs-adaml23e-5/acc/hw}{2.5}
\pndef{e13d/cifar100-20t/lwf/shared/adamw0.1-vs-adaml23e-5/acc/n}{5}
\pndef{e13d/cifar100-20t/lwf/shared/adamw0.1-vs-adaml23e-5/acc/p}{$<$0.001}
\pndef{e13d/cifar100-20t/lwf/shared/adamw0.1-vs-adaml23e-5/acc/wins}{5/5}
\pndef{e13d/cifar100-20t/lwf/shared/adamw0.1-vs-adaml23e-5/probe/ci}{[$+$0.8, $+$2.4]}
\pndef{e13d/cifar100-20t/lwf/shared/adamw0.1-vs-adaml23e-5/probe/diff}{$+$1.6}
\pndef{e13d/cifar100-20t/lwf/shared/adamw0.1-vs-adaml23e-5/probe/hw}{0.8}
\pndef{e13d/cifar100-20t/lwf/shared/adamw0.1-vs-adaml23e-5/probe/n}{5}
\pndef{e13d/cifar100-20t/lwf/shared/adamw0.1-vs-adaml23e-5/probe/p}{0.006}
\pndef{e13d/cifar100-20t/lwf/shared/adamw0.1-vs-adaml23e-5/probe/wins}{5/5}
\pndef{e13d/cifar100-20t/lwf/shared/adamw0.1-vs-adaml25e-4/acc/ci}{[$+$38.5, $+$44.4]}
\pndef{e13d/cifar100-20t/lwf/shared/adamw0.1-vs-adaml25e-4/acc/diff}{$+$41.4}
\pndef{e13d/cifar100-20t/lwf/shared/adamw0.1-vs-adaml25e-4/acc/hw}{3.0}
\pndef{e13d/cifar100-20t/lwf/shared/adamw0.1-vs-adaml25e-4/acc/n}{5}
\pndef{e13d/cifar100-20t/lwf/shared/adamw0.1-vs-adaml25e-4/acc/p}{$<$0.001}
\pndef{e13d/cifar100-20t/lwf/shared/adamw0.1-vs-adaml25e-4/acc/wins}{5/5}
\pndef{e13d/cifar100-20t/lwf/shared/adamw0.1-vs-adaml25e-4/probe/ci}{[$+$12.5, $+$21.6]}
\pndef{e13d/cifar100-20t/lwf/shared/adamw0.1-vs-adaml25e-4/probe/diff}{$+$17.0}
\pndef{e13d/cifar100-20t/lwf/shared/adamw0.1-vs-adaml25e-4/probe/hw}{4.5}
\pndef{e13d/cifar100-20t/lwf/shared/adamw0.1-vs-adaml25e-4/probe/n}{5}
\pndef{e13d/cifar100-20t/lwf/shared/adamw0.1-vs-adaml25e-4/probe/p}{$<$0.001}
\pndef{e13d/cifar100-20t/lwf/shared/adamw0.1-vs-adaml25e-4/probe/wins}{5/5}
\pndef{e13d/cifar100-20t/lwf/shared/adamw0.1-vs-adamw0.05/acc/ci}{[$-$2.6, $+$1.5]}
\pndef{e13d/cifar100-20t/lwf/shared/adamw0.1-vs-adamw0.05/acc/diff}{$-$0.6}
\pndef{e13d/cifar100-20t/lwf/shared/adamw0.1-vs-adamw0.05/acc/hw}{2.1}
\pndef{e13d/cifar100-20t/lwf/shared/adamw0.1-vs-adamw0.05/acc/n}{5}
\pndef{e13d/cifar100-20t/lwf/shared/adamw0.1-vs-adamw0.05/acc/p}{0.496}
\pndef{e13d/cifar100-20t/lwf/shared/adamw0.1-vs-adamw0.05/acc/wins}{2/5}
\pndef{e13d/cifar100-20t/lwf/shared/adamw0.1-vs-adamw0.05/probe/ci}{[$-$0.4, $+$0.3]}
\pndef{e13d/cifar100-20t/lwf/shared/adamw0.1-vs-adamw0.05/probe/diff}{0.0}
\pndef{e13d/cifar100-20t/lwf/shared/adamw0.1-vs-adamw0.05/probe/hw}{0.3}
\pndef{e13d/cifar100-20t/lwf/shared/adamw0.1-vs-adamw0.05/probe/n}{5}
\pndef{e13d/cifar100-20t/lwf/shared/adamw0.1-vs-adamw0.05/probe/p}{0.794}
\pndef{e13d/cifar100-20t/lwf/shared/adamw0.1-vs-adamw0.05/probe/wins}{2/5}
\pndef{e13d/cifar100-20t/lwf/shared/adamw0.1-vs-adamw1e-2/acc/ci}{[$-$2.1, $-$0.4]}
\pndef{e13d/cifar100-20t/lwf/shared/adamw0.1-vs-adamw1e-2/acc/diff}{$-$1.3}
\pndef{e13d/cifar100-20t/lwf/shared/adamw0.1-vs-adamw1e-2/acc/hw}{0.8}
\pndef{e13d/cifar100-20t/lwf/shared/adamw0.1-vs-adamw1e-2/acc/n}{5}
\pndef{e13d/cifar100-20t/lwf/shared/adamw0.1-vs-adamw1e-2/acc/p}{0.014}
\pndef{e13d/cifar100-20t/lwf/shared/adamw0.1-vs-adamw1e-2/acc/wins}{0/5}
\pndef{e13d/cifar100-20t/lwf/shared/adamw0.1-vs-adamw1e-2/probe/ci}{[$-$0.3, $+$0.2]}
\pndef{e13d/cifar100-20t/lwf/shared/adamw0.1-vs-adamw1e-2/probe/diff}{0.0}
\pndef{e13d/cifar100-20t/lwf/shared/adamw0.1-vs-adamw1e-2/probe/hw}{0.3}
\pndef{e13d/cifar100-20t/lwf/shared/adamw0.1-vs-adamw1e-2/probe/n}{5}
\pndef{e13d/cifar100-20t/lwf/shared/adamw0.1-vs-adamw1e-2/probe/p}{0.637}
\pndef{e13d/cifar100-20t/lwf/shared/adamw0.1-vs-adamw1e-2/probe/wins}{3/5}
\pndef{e13d/cifar100-20t/lwf/shared/adamw0.1-vs-adamw1e-3/acc/ci}{[$-$3.2, $-$0.6]}
\pndef{e13d/cifar100-20t/lwf/shared/adamw0.1-vs-adamw1e-3/acc/diff}{$-$1.9}
\pndef{e13d/cifar100-20t/lwf/shared/adamw0.1-vs-adamw1e-3/acc/hw}{1.3}
\pndef{e13d/cifar100-20t/lwf/shared/adamw0.1-vs-adamw1e-3/acc/n}{5}
\pndef{e13d/cifar100-20t/lwf/shared/adamw0.1-vs-adamw1e-3/acc/p}{0.014}
\pndef{e13d/cifar100-20t/lwf/shared/adamw0.1-vs-adamw1e-3/acc/wins}{0/5}
\pndef{e13d/cifar100-20t/lwf/shared/adamw0.1-vs-adamw1e-3/probe/ci}{[$-$0.7, $+$0.5]}
\pndef{e13d/cifar100-20t/lwf/shared/adamw0.1-vs-adamw1e-3/probe/diff}{$-$0.1}
\pndef{e13d/cifar100-20t/lwf/shared/adamw0.1-vs-adamw1e-3/probe/hw}{0.6}
\pndef{e13d/cifar100-20t/lwf/shared/adamw0.1-vs-adamw1e-3/probe/n}{5}
\pndef{e13d/cifar100-20t/lwf/shared/adamw0.1-vs-adamw1e-3/probe/p}{0.553}
\pndef{e13d/cifar100-20t/lwf/shared/adamw0.1-vs-adamw1e-3/probe/wins}{1/5}
\pndef{e13d/cifar100-20t/lwf/shared/adamw0.1-vs-adamw1e-4/acc/ci}{[$-$3.2, $-$0.3]}
\pndef{e13d/cifar100-20t/lwf/shared/adamw0.1-vs-adamw1e-4/acc/diff}{$-$1.7}
\pndef{e13d/cifar100-20t/lwf/shared/adamw0.1-vs-adamw1e-4/acc/hw}{1.5}
\pndef{e13d/cifar100-20t/lwf/shared/adamw0.1-vs-adamw1e-4/acc/n}{5}
\pndef{e13d/cifar100-20t/lwf/shared/adamw0.1-vs-adamw1e-4/acc/p}{0.031}
\pndef{e13d/cifar100-20t/lwf/shared/adamw0.1-vs-adamw1e-4/acc/wins}{0/5}
\pndef{e13d/cifar100-20t/lwf/shared/adamw0.1-vs-adamw1e-4/probe/ci}{[$-$0.4, $+$0.3]}
\pndef{e13d/cifar100-20t/lwf/shared/adamw0.1-vs-adamw1e-4/probe/diff}{$-$0.1}
\pndef{e13d/cifar100-20t/lwf/shared/adamw0.1-vs-adamw1e-4/probe/hw}{0.3}
\pndef{e13d/cifar100-20t/lwf/shared/adamw0.1-vs-adamw1e-4/probe/n}{5}
\pndef{e13d/cifar100-20t/lwf/shared/adamw0.1-vs-adamw1e-4/probe/p}{0.571}
\pndef{e13d/cifar100-20t/lwf/shared/adamw0.1-vs-adamw1e-4/probe/wins}{3/5}
\pndef{e13d/cifar100-20t/lwf/shared/adamw0.1-vs-sgd1e-4/acc/ci}{[$-$4.7, $-$0.8]}
\pndef{e13d/cifar100-20t/lwf/shared/adamw0.1-vs-sgd1e-4/acc/diff}{$-$2.7}
\pndef{e13d/cifar100-20t/lwf/shared/adamw0.1-vs-sgd1e-4/acc/hw}{1.9}
\pndef{e13d/cifar100-20t/lwf/shared/adamw0.1-vs-sgd1e-4/acc/n}{5}
\pndef{e13d/cifar100-20t/lwf/shared/adamw0.1-vs-sgd1e-4/acc/p}{0.018}
\pndef{e13d/cifar100-20t/lwf/shared/adamw0.1-vs-sgd1e-4/acc/wins}{0/5}
\pndef{e13d/cifar100-20t/lwf/shared/adamw0.1-vs-sgd1e-4/probe/ci}{[$+$1.3, $+$3.3]}
\pndef{e13d/cifar100-20t/lwf/shared/adamw0.1-vs-sgd1e-4/probe/diff}{$+$2.3}
\pndef{e13d/cifar100-20t/lwf/shared/adamw0.1-vs-sgd1e-4/probe/hw}{1.0}
\pndef{e13d/cifar100-20t/lwf/shared/adamw0.1-vs-sgd1e-4/probe/n}{5}
\pndef{e13d/cifar100-20t/lwf/shared/adamw0.1-vs-sgd1e-4/probe/p}{0.003}
\pndef{e13d/cifar100-20t/lwf/shared/adamw0.1-vs-sgd1e-4/probe/wins}{5/5}
\pndef{e13d/cifar100-20t/lwf/shared/adamw1e-2-vs-adam0/acc/ci}{[$-$1.4, $+$0.9]}
\pndef{e13d/cifar100-20t/lwf/shared/adamw1e-2-vs-adam0/acc/diff}{$-$0.2}
\pndef{e13d/cifar100-20t/lwf/shared/adamw1e-2-vs-adam0/acc/hw}{1.1}
\pndef{e13d/cifar100-20t/lwf/shared/adamw1e-2-vs-adam0/acc/n}{5}
\pndef{e13d/cifar100-20t/lwf/shared/adamw1e-2-vs-adam0/acc/p}{0.607}
\pndef{e13d/cifar100-20t/lwf/shared/adamw1e-2-vs-adam0/acc/wins}{2/5}
\pndef{e13d/cifar100-20t/lwf/shared/adamw1e-2-vs-adam0/probe/ci}{[$-$0.4, 0.0]}
\pndef{e13d/cifar100-20t/lwf/shared/adamw1e-2-vs-adam0/probe/diff}{$-$0.2}
\pndef{e13d/cifar100-20t/lwf/shared/adamw1e-2-vs-adam0/probe/hw}{0.2}
\pndef{e13d/cifar100-20t/lwf/shared/adamw1e-2-vs-adam0/probe/n}{5}
\pndef{e13d/cifar100-20t/lwf/shared/adamw1e-2-vs-adam0/probe/p}{0.042}
\pndef{e13d/cifar100-20t/lwf/shared/adamw1e-2-vs-adam0/probe/wins}{1/5}
\pndef{e13d/cifar100-20t/lwf/shared/adamw1e-2-vs-adaml21e-3/acc/ci}{[$+$44.2, $+$47.4]}
\pndef{e13d/cifar100-20t/lwf/shared/adamw1e-2-vs-adaml21e-3/acc/diff}{$+$45.8}
\pndef{e13d/cifar100-20t/lwf/shared/adamw1e-2-vs-adaml21e-3/acc/hw}{1.6}
\pndef{e13d/cifar100-20t/lwf/shared/adamw1e-2-vs-adaml21e-3/acc/n}{5}
\pndef{e13d/cifar100-20t/lwf/shared/adamw1e-2-vs-adaml21e-3/acc/p}{$<$0.001}
\pndef{e13d/cifar100-20t/lwf/shared/adamw1e-2-vs-adaml21e-3/acc/wins}{5/5}
\pndef{e13d/cifar100-20t/lwf/shared/adamw1e-2-vs-adaml21e-3/probe/ci}{[$+$20.2, $+$26.2]}
\pndef{e13d/cifar100-20t/lwf/shared/adamw1e-2-vs-adaml21e-3/probe/diff}{$+$23.2}
\pndef{e13d/cifar100-20t/lwf/shared/adamw1e-2-vs-adaml21e-3/probe/hw}{3.0}
\pndef{e13d/cifar100-20t/lwf/shared/adamw1e-2-vs-adaml21e-3/probe/n}{5}
\pndef{e13d/cifar100-20t/lwf/shared/adamw1e-2-vs-adaml21e-3/probe/p}{$<$0.001}
\pndef{e13d/cifar100-20t/lwf/shared/adamw1e-2-vs-adaml21e-3/probe/wins}{5/5}
\pndef{e13d/cifar100-20t/lwf/shared/adamw1e-2-vs-adaml21e-4/acc/ci}{[$+$13.2, $+$20.3]}
\pndef{e13d/cifar100-20t/lwf/shared/adamw1e-2-vs-adaml21e-4/acc/diff}{$+$16.7}
\pndef{e13d/cifar100-20t/lwf/shared/adamw1e-2-vs-adaml21e-4/acc/hw}{3.5}
\pndef{e13d/cifar100-20t/lwf/shared/adamw1e-2-vs-adaml21e-4/acc/n}{5}
\pndef{e13d/cifar100-20t/lwf/shared/adamw1e-2-vs-adaml21e-4/acc/p}{$<$0.001}
\pndef{e13d/cifar100-20t/lwf/shared/adamw1e-2-vs-adaml21e-4/acc/wins}{5/5}
\pndef{e13d/cifar100-20t/lwf/shared/adamw1e-2-vs-adaml21e-4/probe/ci}{[$+$2.2, $+$4.2]}
\pndef{e13d/cifar100-20t/lwf/shared/adamw1e-2-vs-adaml21e-4/probe/diff}{$+$3.2}
\pndef{e13d/cifar100-20t/lwf/shared/adamw1e-2-vs-adaml21e-4/probe/hw}{1.0}
\pndef{e13d/cifar100-20t/lwf/shared/adamw1e-2-vs-adaml21e-4/probe/n}{5}
\pndef{e13d/cifar100-20t/lwf/shared/adamw1e-2-vs-adaml21e-4/probe/p}{$<$0.001}
\pndef{e13d/cifar100-20t/lwf/shared/adamw1e-2-vs-adaml21e-4/probe/wins}{5/5}
\pndef{e13d/cifar100-20t/lwf/shared/adamw1e-2-vs-adaml21e-5/acc/ci}{[$+$5.2, $+$8.3]}
\pndef{e13d/cifar100-20t/lwf/shared/adamw1e-2-vs-adaml21e-5/acc/diff}{$+$6.8}
\pndef{e13d/cifar100-20t/lwf/shared/adamw1e-2-vs-adaml21e-5/acc/hw}{1.5}
\pndef{e13d/cifar100-20t/lwf/shared/adamw1e-2-vs-adaml21e-5/acc/n}{5}
\pndef{e13d/cifar100-20t/lwf/shared/adamw1e-2-vs-adaml21e-5/acc/p}{$<$0.001}
\pndef{e13d/cifar100-20t/lwf/shared/adamw1e-2-vs-adaml21e-5/acc/wins}{5/5}
\pndef{e13d/cifar100-20t/lwf/shared/adamw1e-2-vs-adaml21e-5/probe/ci}{[$+$0.4, $+$1.2]}
\pndef{e13d/cifar100-20t/lwf/shared/adamw1e-2-vs-adaml21e-5/probe/diff}{$+$0.8}
\pndef{e13d/cifar100-20t/lwf/shared/adamw1e-2-vs-adaml21e-5/probe/hw}{0.4}
\pndef{e13d/cifar100-20t/lwf/shared/adamw1e-2-vs-adaml21e-5/probe/n}{5}
\pndef{e13d/cifar100-20t/lwf/shared/adamw1e-2-vs-adaml21e-5/probe/p}{0.005}
\pndef{e13d/cifar100-20t/lwf/shared/adamw1e-2-vs-adaml21e-5/probe/wins}{5/5}
\pndef{e13d/cifar100-20t/lwf/shared/adamw1e-2-vs-adaml23e-5/acc/ci}{[$+$7.3, $+$12.0]}
\pndef{e13d/cifar100-20t/lwf/shared/adamw1e-2-vs-adaml23e-5/acc/diff}{$+$9.7}
\pndef{e13d/cifar100-20t/lwf/shared/adamw1e-2-vs-adaml23e-5/acc/hw}{2.4}
\pndef{e13d/cifar100-20t/lwf/shared/adamw1e-2-vs-adaml23e-5/acc/n}{5}
\pndef{e13d/cifar100-20t/lwf/shared/adamw1e-2-vs-adaml23e-5/acc/p}{$<$0.001}
\pndef{e13d/cifar100-20t/lwf/shared/adamw1e-2-vs-adaml23e-5/acc/wins}{5/5}
\pndef{e13d/cifar100-20t/lwf/shared/adamw1e-2-vs-adaml23e-5/probe/ci}{[$+$0.7, $+$2.6]}
\pndef{e13d/cifar100-20t/lwf/shared/adamw1e-2-vs-adaml23e-5/probe/diff}{$+$1.7}
\pndef{e13d/cifar100-20t/lwf/shared/adamw1e-2-vs-adaml23e-5/probe/hw}{0.9}
\pndef{e13d/cifar100-20t/lwf/shared/adamw1e-2-vs-adaml23e-5/probe/n}{5}
\pndef{e13d/cifar100-20t/lwf/shared/adamw1e-2-vs-adaml23e-5/probe/p}{0.008}
\pndef{e13d/cifar100-20t/lwf/shared/adamw1e-2-vs-adaml23e-5/probe/wins}{5/5}
\pndef{e13d/cifar100-20t/lwf/shared/adamw1e-2-vs-adaml25e-4/acc/ci}{[$+$39.3, $+$46.0]}
\pndef{e13d/cifar100-20t/lwf/shared/adamw1e-2-vs-adaml25e-4/acc/diff}{$+$42.7}
\pndef{e13d/cifar100-20t/lwf/shared/adamw1e-2-vs-adaml25e-4/acc/hw}{3.4}
\pndef{e13d/cifar100-20t/lwf/shared/adamw1e-2-vs-adaml25e-4/acc/n}{5}
\pndef{e13d/cifar100-20t/lwf/shared/adamw1e-2-vs-adaml25e-4/acc/p}{$<$0.001}
\pndef{e13d/cifar100-20t/lwf/shared/adamw1e-2-vs-adaml25e-4/acc/wins}{5/5}
\pndef{e13d/cifar100-20t/lwf/shared/adamw1e-2-vs-adaml25e-4/probe/ci}{[$+$12.4, $+$21.8]}
\pndef{e13d/cifar100-20t/lwf/shared/adamw1e-2-vs-adaml25e-4/probe/diff}{$+$17.1}
\pndef{e13d/cifar100-20t/lwf/shared/adamw1e-2-vs-adaml25e-4/probe/hw}{4.7}
\pndef{e13d/cifar100-20t/lwf/shared/adamw1e-2-vs-adaml25e-4/probe/n}{5}
\pndef{e13d/cifar100-20t/lwf/shared/adamw1e-2-vs-adaml25e-4/probe/p}{$<$0.001}
\pndef{e13d/cifar100-20t/lwf/shared/adamw1e-2-vs-adaml25e-4/probe/wins}{5/5}
\pndef{e13d/cifar100-20t/lwf/shared/adamw1e-2-vs-adamw0.05/acc/ci}{[$-$1.1, $+$2.5]}
\pndef{e13d/cifar100-20t/lwf/shared/adamw1e-2-vs-adamw0.05/acc/diff}{$+$0.7}
\pndef{e13d/cifar100-20t/lwf/shared/adamw1e-2-vs-adamw0.05/acc/hw}{1.8}
\pndef{e13d/cifar100-20t/lwf/shared/adamw1e-2-vs-adamw0.05/acc/n}{5}
\pndef{e13d/cifar100-20t/lwf/shared/adamw1e-2-vs-adamw0.05/acc/p}{0.339}
\pndef{e13d/cifar100-20t/lwf/shared/adamw1e-2-vs-adamw0.05/acc/wins}{3/5}
\pndef{e13d/cifar100-20t/lwf/shared/adamw1e-2-vs-adamw0.05/probe/ci}{[$-$0.3, $+$0.3]}
\pndef{e13d/cifar100-20t/lwf/shared/adamw1e-2-vs-adamw0.05/probe/diff}{0.0}
\pndef{e13d/cifar100-20t/lwf/shared/adamw1e-2-vs-adamw0.05/probe/hw}{0.3}
\pndef{e13d/cifar100-20t/lwf/shared/adamw1e-2-vs-adamw0.05/probe/n}{5}
\pndef{e13d/cifar100-20t/lwf/shared/adamw1e-2-vs-adamw0.05/probe/p}{0.899}
\pndef{e13d/cifar100-20t/lwf/shared/adamw1e-2-vs-adamw0.05/probe/wins}{1/5}
\pndef{e13d/cifar100-20t/lwf/shared/adamw1e-2-vs-adamw0.1/acc/ci}{[$+$0.4, $+$2.1]}
\pndef{e13d/cifar100-20t/lwf/shared/adamw1e-2-vs-adamw0.1/acc/diff}{$+$1.3}
\pndef{e13d/cifar100-20t/lwf/shared/adamw1e-2-vs-adamw0.1/acc/hw}{0.8}
\pndef{e13d/cifar100-20t/lwf/shared/adamw1e-2-vs-adamw0.1/acc/n}{5}
\pndef{e13d/cifar100-20t/lwf/shared/adamw1e-2-vs-adamw0.1/acc/p}{0.014}
\pndef{e13d/cifar100-20t/lwf/shared/adamw1e-2-vs-adamw0.1/acc/wins}{5/5}
\pndef{e13d/cifar100-20t/lwf/shared/adamw1e-2-vs-adamw0.1/probe/ci}{[$-$0.2, $+$0.3]}
\pndef{e13d/cifar100-20t/lwf/shared/adamw1e-2-vs-adamw0.1/probe/diff}{0.0}
\pndef{e13d/cifar100-20t/lwf/shared/adamw1e-2-vs-adamw0.1/probe/hw}{0.3}
\pndef{e13d/cifar100-20t/lwf/shared/adamw1e-2-vs-adamw0.1/probe/n}{5}
\pndef{e13d/cifar100-20t/lwf/shared/adamw1e-2-vs-adamw0.1/probe/p}{0.637}
\pndef{e13d/cifar100-20t/lwf/shared/adamw1e-2-vs-adamw0.1/probe/wins}{2/5}
\pndef{e13d/cifar100-20t/lwf/shared/adamw1e-2-vs-adamw1e-3/acc/ci}{[$-$2.1, $+$0.9]}
\pndef{e13d/cifar100-20t/lwf/shared/adamw1e-2-vs-adamw1e-3/acc/diff}{$-$0.6}
\pndef{e13d/cifar100-20t/lwf/shared/adamw1e-2-vs-adamw1e-3/acc/hw}{1.5}
\pndef{e13d/cifar100-20t/lwf/shared/adamw1e-2-vs-adamw1e-3/acc/n}{5}
\pndef{e13d/cifar100-20t/lwf/shared/adamw1e-2-vs-adamw1e-3/acc/p}{0.301}
\pndef{e13d/cifar100-20t/lwf/shared/adamw1e-2-vs-adamw1e-3/acc/wins}{2/5}
\pndef{e13d/cifar100-20t/lwf/shared/adamw1e-2-vs-adamw1e-3/probe/ci}{[$-$0.7, $+$0.5]}
\pndef{e13d/cifar100-20t/lwf/shared/adamw1e-2-vs-adamw1e-3/probe/diff}{$-$0.1}
\pndef{e13d/cifar100-20t/lwf/shared/adamw1e-2-vs-adamw1e-3/probe/hw}{0.6}
\pndef{e13d/cifar100-20t/lwf/shared/adamw1e-2-vs-adamw1e-3/probe/n}{5}
\pndef{e13d/cifar100-20t/lwf/shared/adamw1e-2-vs-adamw1e-3/probe/p}{0.689}
\pndef{e13d/cifar100-20t/lwf/shared/adamw1e-2-vs-adamw1e-3/probe/wins}{1/5}
\pndef{e13d/cifar100-20t/lwf/shared/adamw1e-2-vs-adamw1e-4/acc/ci}{[$-$1.8, $+$0.8]}
\pndef{e13d/cifar100-20t/lwf/shared/adamw1e-2-vs-adamw1e-4/acc/diff}{$-$0.5}
\pndef{e13d/cifar100-20t/lwf/shared/adamw1e-2-vs-adamw1e-4/acc/hw}{1.3}
\pndef{e13d/cifar100-20t/lwf/shared/adamw1e-2-vs-adamw1e-4/acc/n}{5}
\pndef{e13d/cifar100-20t/lwf/shared/adamw1e-2-vs-adamw1e-4/acc/p}{0.355}
\pndef{e13d/cifar100-20t/lwf/shared/adamw1e-2-vs-adamw1e-4/acc/wins}{2/5}
\pndef{e13d/cifar100-20t/lwf/shared/adamw1e-2-vs-adamw1e-4/probe/ci}{[$-$0.3, $+$0.2]}
\pndef{e13d/cifar100-20t/lwf/shared/adamw1e-2-vs-adamw1e-4/probe/diff}{0.0}
\pndef{e13d/cifar100-20t/lwf/shared/adamw1e-2-vs-adamw1e-4/probe/hw}{0.3}
\pndef{e13d/cifar100-20t/lwf/shared/adamw1e-2-vs-adamw1e-4/probe/n}{5}
\pndef{e13d/cifar100-20t/lwf/shared/adamw1e-2-vs-adamw1e-4/probe/p}{0.788}
\pndef{e13d/cifar100-20t/lwf/shared/adamw1e-2-vs-adamw1e-4/probe/wins}{3/5}
\pndef{e13d/cifar100-20t/lwf/shared/adamw1e-2-vs-sgd1e-4/acc/ci}{[$-$3.2, $+$0.2]}
\pndef{e13d/cifar100-20t/lwf/shared/adamw1e-2-vs-sgd1e-4/acc/diff}{$-$1.5}
\pndef{e13d/cifar100-20t/lwf/shared/adamw1e-2-vs-sgd1e-4/acc/hw}{1.7}
\pndef{e13d/cifar100-20t/lwf/shared/adamw1e-2-vs-sgd1e-4/acc/n}{5}
\pndef{e13d/cifar100-20t/lwf/shared/adamw1e-2-vs-sgd1e-4/acc/p}{0.074}
\pndef{e13d/cifar100-20t/lwf/shared/adamw1e-2-vs-sgd1e-4/acc/wins}{1/5}
\pndef{e13d/cifar100-20t/lwf/shared/adamw1e-2-vs-sgd1e-4/probe/ci}{[$+$1.5, $+$3.1]}
\pndef{e13d/cifar100-20t/lwf/shared/adamw1e-2-vs-sgd1e-4/probe/diff}{$+$2.3}
\pndef{e13d/cifar100-20t/lwf/shared/adamw1e-2-vs-sgd1e-4/probe/hw}{0.8}
\pndef{e13d/cifar100-20t/lwf/shared/adamw1e-2-vs-sgd1e-4/probe/n}{5}
\pndef{e13d/cifar100-20t/lwf/shared/adamw1e-2-vs-sgd1e-4/probe/p}{0.001}
\pndef{e13d/cifar100-20t/lwf/shared/adamw1e-2-vs-sgd1e-4/probe/wins}{5/5}
\pndef{e13d/cifar100-20t/lwf/shared/adamw1e-3-vs-adam0/acc/ci}{[$-$0.7, $+$1.6]}
\pndef{e13d/cifar100-20t/lwf/shared/adamw1e-3-vs-adam0/acc/diff}{$+$0.4}
\pndef{e13d/cifar100-20t/lwf/shared/adamw1e-3-vs-adam0/acc/hw}{1.2}
\pndef{e13d/cifar100-20t/lwf/shared/adamw1e-3-vs-adam0/acc/n}{5}
\pndef{e13d/cifar100-20t/lwf/shared/adamw1e-3-vs-adam0/acc/p}{0.377}
\pndef{e13d/cifar100-20t/lwf/shared/adamw1e-3-vs-adam0/acc/wins}{3/5}
\pndef{e13d/cifar100-20t/lwf/shared/adamw1e-3-vs-adam0/probe/ci}{[$-$0.7, $+$0.5]}
\pndef{e13d/cifar100-20t/lwf/shared/adamw1e-3-vs-adam0/probe/diff}{$-$0.1}
\pndef{e13d/cifar100-20t/lwf/shared/adamw1e-3-vs-adam0/probe/hw}{0.6}
\pndef{e13d/cifar100-20t/lwf/shared/adamw1e-3-vs-adam0/probe/n}{5}
\pndef{e13d/cifar100-20t/lwf/shared/adamw1e-3-vs-adam0/probe/p}{0.587}
\pndef{e13d/cifar100-20t/lwf/shared/adamw1e-3-vs-adam0/probe/wins}{3/5}
\pndef{e13d/cifar100-20t/lwf/shared/adamw1e-3-vs-adaml21e-3/acc/ci}{[$+$44.9, $+$48.1]}
\pndef{e13d/cifar100-20t/lwf/shared/adamw1e-3-vs-adaml21e-3/acc/diff}{$+$46.5}
\pndef{e13d/cifar100-20t/lwf/shared/adamw1e-3-vs-adaml21e-3/acc/hw}{1.6}
\pndef{e13d/cifar100-20t/lwf/shared/adamw1e-3-vs-adaml21e-3/acc/n}{5}
\pndef{e13d/cifar100-20t/lwf/shared/adamw1e-3-vs-adaml21e-3/acc/p}{$<$0.001}
\pndef{e13d/cifar100-20t/lwf/shared/adamw1e-3-vs-adaml21e-3/acc/wins}{5/5}
\pndef{e13d/cifar100-20t/lwf/shared/adamw1e-3-vs-adaml21e-3/probe/ci}{[$+$20.1, $+$26.5]}
\pndef{e13d/cifar100-20t/lwf/shared/adamw1e-3-vs-adaml21e-3/probe/diff}{$+$23.3}
\pndef{e13d/cifar100-20t/lwf/shared/adamw1e-3-vs-adaml21e-3/probe/hw}{3.2}
\pndef{e13d/cifar100-20t/lwf/shared/adamw1e-3-vs-adaml21e-3/probe/n}{5}
\pndef{e13d/cifar100-20t/lwf/shared/adamw1e-3-vs-adaml21e-3/probe/p}{$<$0.001}
\pndef{e13d/cifar100-20t/lwf/shared/adamw1e-3-vs-adaml21e-3/probe/wins}{5/5}
\pndef{e13d/cifar100-20t/lwf/shared/adamw1e-3-vs-adaml21e-4/acc/ci}{[$+$14.9, $+$19.9]}
\pndef{e13d/cifar100-20t/lwf/shared/adamw1e-3-vs-adaml21e-4/acc/diff}{$+$17.4}
\pndef{e13d/cifar100-20t/lwf/shared/adamw1e-3-vs-adaml21e-4/acc/hw}{2.5}
\pndef{e13d/cifar100-20t/lwf/shared/adamw1e-3-vs-adaml21e-4/acc/n}{5}
\pndef{e13d/cifar100-20t/lwf/shared/adamw1e-3-vs-adaml21e-4/acc/p}{$<$0.001}
\pndef{e13d/cifar100-20t/lwf/shared/adamw1e-3-vs-adaml21e-4/acc/wins}{5/5}
\pndef{e13d/cifar100-20t/lwf/shared/adamw1e-3-vs-adaml21e-4/probe/ci}{[$+$2.1, $+$4.5]}
\pndef{e13d/cifar100-20t/lwf/shared/adamw1e-3-vs-adaml21e-4/probe/diff}{$+$3.3}
\pndef{e13d/cifar100-20t/lwf/shared/adamw1e-3-vs-adaml21e-4/probe/hw}{1.2}
\pndef{e13d/cifar100-20t/lwf/shared/adamw1e-3-vs-adaml21e-4/probe/n}{5}
\pndef{e13d/cifar100-20t/lwf/shared/adamw1e-3-vs-adaml21e-4/probe/p}{0.002}
\pndef{e13d/cifar100-20t/lwf/shared/adamw1e-3-vs-adaml21e-4/probe/wins}{5/5}
\pndef{e13d/cifar100-20t/lwf/shared/adamw1e-3-vs-adaml21e-5/acc/ci}{[$+$5.7, $+$9.1]}
\pndef{e13d/cifar100-20t/lwf/shared/adamw1e-3-vs-adaml21e-5/acc/diff}{$+$7.4}
\pndef{e13d/cifar100-20t/lwf/shared/adamw1e-3-vs-adaml21e-5/acc/hw}{1.7}
\pndef{e13d/cifar100-20t/lwf/shared/adamw1e-3-vs-adaml21e-5/acc/n}{5}
\pndef{e13d/cifar100-20t/lwf/shared/adamw1e-3-vs-adaml21e-5/acc/p}{$<$0.001}
\pndef{e13d/cifar100-20t/lwf/shared/adamw1e-3-vs-adaml21e-5/acc/wins}{5/5}
\pndef{e13d/cifar100-20t/lwf/shared/adamw1e-3-vs-adaml21e-5/probe/ci}{[$+$0.4, $+$1.3]}
\pndef{e13d/cifar100-20t/lwf/shared/adamw1e-3-vs-adaml21e-5/probe/diff}{$+$0.9}
\pndef{e13d/cifar100-20t/lwf/shared/adamw1e-3-vs-adaml21e-5/probe/hw}{0.4}
\pndef{e13d/cifar100-20t/lwf/shared/adamw1e-3-vs-adaml21e-5/probe/n}{5}
\pndef{e13d/cifar100-20t/lwf/shared/adamw1e-3-vs-adaml21e-5/probe/p}{0.005}
\pndef{e13d/cifar100-20t/lwf/shared/adamw1e-3-vs-adaml21e-5/probe/wins}{5/5}
\pndef{e13d/cifar100-20t/lwf/shared/adamw1e-3-vs-adaml23e-5/acc/ci}{[$+$8.5, $+$12.1]}
\pndef{e13d/cifar100-20t/lwf/shared/adamw1e-3-vs-adaml23e-5/acc/diff}{$+$10.3}
\pndef{e13d/cifar100-20t/lwf/shared/adamw1e-3-vs-adaml23e-5/acc/hw}{1.8}
\pndef{e13d/cifar100-20t/lwf/shared/adamw1e-3-vs-adaml23e-5/acc/n}{5}
\pndef{e13d/cifar100-20t/lwf/shared/adamw1e-3-vs-adaml23e-5/acc/p}{$<$0.001}
\pndef{e13d/cifar100-20t/lwf/shared/adamw1e-3-vs-adaml23e-5/acc/wins}{5/5}
\pndef{e13d/cifar100-20t/lwf/shared/adamw1e-3-vs-adaml23e-5/probe/ci}{[$+$0.4, $+$3.1]}
\pndef{e13d/cifar100-20t/lwf/shared/adamw1e-3-vs-adaml23e-5/probe/diff}{$+$1.7}
\pndef{e13d/cifar100-20t/lwf/shared/adamw1e-3-vs-adaml23e-5/probe/hw}{1.4}
\pndef{e13d/cifar100-20t/lwf/shared/adamw1e-3-vs-adaml23e-5/probe/n}{5}
\pndef{e13d/cifar100-20t/lwf/shared/adamw1e-3-vs-adaml23e-5/probe/p}{0.025}
\pndef{e13d/cifar100-20t/lwf/shared/adamw1e-3-vs-adaml23e-5/probe/wins}{5/5}
\pndef{e13d/cifar100-20t/lwf/shared/adamw1e-3-vs-adaml25e-4/acc/ci}{[$+$41.0, $+$45.6]}
\pndef{e13d/cifar100-20t/lwf/shared/adamw1e-3-vs-adaml25e-4/acc/diff}{$+$43.3}
\pndef{e13d/cifar100-20t/lwf/shared/adamw1e-3-vs-adaml25e-4/acc/hw}{2.3}
\pndef{e13d/cifar100-20t/lwf/shared/adamw1e-3-vs-adaml25e-4/acc/n}{5}
\pndef{e13d/cifar100-20t/lwf/shared/adamw1e-3-vs-adaml25e-4/acc/p}{$<$0.001}
\pndef{e13d/cifar100-20t/lwf/shared/adamw1e-3-vs-adaml25e-4/acc/wins}{5/5}
\pndef{e13d/cifar100-20t/lwf/shared/adamw1e-3-vs-adaml25e-4/probe/ci}{[$+$12.2, $+$22.1]}
\pndef{e13d/cifar100-20t/lwf/shared/adamw1e-3-vs-adaml25e-4/probe/diff}{$+$17.2}
\pndef{e13d/cifar100-20t/lwf/shared/adamw1e-3-vs-adaml25e-4/probe/hw}{5.0}
\pndef{e13d/cifar100-20t/lwf/shared/adamw1e-3-vs-adaml25e-4/probe/n}{5}
\pndef{e13d/cifar100-20t/lwf/shared/adamw1e-3-vs-adaml25e-4/probe/p}{$<$0.001}
\pndef{e13d/cifar100-20t/lwf/shared/adamw1e-3-vs-adaml25e-4/probe/wins}{5/5}
\pndef{e13d/cifar100-20t/lwf/shared/adamw1e-3-vs-adamw0.05/acc/ci}{[$+$0.1, $+$2.6]}
\pndef{e13d/cifar100-20t/lwf/shared/adamw1e-3-vs-adamw0.05/acc/diff}{$+$1.3}
\pndef{e13d/cifar100-20t/lwf/shared/adamw1e-3-vs-adamw0.05/acc/hw}{1.3}
\pndef{e13d/cifar100-20t/lwf/shared/adamw1e-3-vs-adamw0.05/acc/n}{5}
\pndef{e13d/cifar100-20t/lwf/shared/adamw1e-3-vs-adamw0.05/acc/p}{0.044}
\pndef{e13d/cifar100-20t/lwf/shared/adamw1e-3-vs-adamw0.05/acc/wins}{4/5}
\pndef{e13d/cifar100-20t/lwf/shared/adamw1e-3-vs-adamw0.05/probe/ci}{[$-$0.3, $+$0.5]}
\pndef{e13d/cifar100-20t/lwf/shared/adamw1e-3-vs-adamw0.05/probe/diff}{$+$0.1}
\pndef{e13d/cifar100-20t/lwf/shared/adamw1e-3-vs-adamw0.05/probe/hw}{0.4}
\pndef{e13d/cifar100-20t/lwf/shared/adamw1e-3-vs-adamw0.05/probe/n}{5}
\pndef{e13d/cifar100-20t/lwf/shared/adamw1e-3-vs-adamw0.05/probe/p}{0.525}
\pndef{e13d/cifar100-20t/lwf/shared/adamw1e-3-vs-adamw0.05/probe/wins}{3/5}
\pndef{e13d/cifar100-20t/lwf/shared/adamw1e-3-vs-adamw0.1/acc/ci}{[$+$0.6, $+$3.2]}
\pndef{e13d/cifar100-20t/lwf/shared/adamw1e-3-vs-adamw0.1/acc/diff}{$+$1.9}
\pndef{e13d/cifar100-20t/lwf/shared/adamw1e-3-vs-adamw0.1/acc/hw}{1.3}
\pndef{e13d/cifar100-20t/lwf/shared/adamw1e-3-vs-adamw0.1/acc/n}{5}
\pndef{e13d/cifar100-20t/lwf/shared/adamw1e-3-vs-adamw0.1/acc/p}{0.014}
\pndef{e13d/cifar100-20t/lwf/shared/adamw1e-3-vs-adamw0.1/acc/wins}{5/5}
\pndef{e13d/cifar100-20t/lwf/shared/adamw1e-3-vs-adamw0.1/probe/ci}{[$-$0.5, $+$0.7]}
\pndef{e13d/cifar100-20t/lwf/shared/adamw1e-3-vs-adamw0.1/probe/diff}{$+$0.1}
\pndef{e13d/cifar100-20t/lwf/shared/adamw1e-3-vs-adamw0.1/probe/hw}{0.6}
\pndef{e13d/cifar100-20t/lwf/shared/adamw1e-3-vs-adamw0.1/probe/n}{5}
\pndef{e13d/cifar100-20t/lwf/shared/adamw1e-3-vs-adamw0.1/probe/p}{0.553}
\pndef{e13d/cifar100-20t/lwf/shared/adamw1e-3-vs-adamw0.1/probe/wins}{4/5}
\pndef{e13d/cifar100-20t/lwf/shared/adamw1e-3-vs-adamw1e-2/acc/ci}{[$-$0.9, $+$2.1]}
\pndef{e13d/cifar100-20t/lwf/shared/adamw1e-3-vs-adamw1e-2/acc/diff}{$+$0.6}
\pndef{e13d/cifar100-20t/lwf/shared/adamw1e-3-vs-adamw1e-2/acc/hw}{1.5}
\pndef{e13d/cifar100-20t/lwf/shared/adamw1e-3-vs-adamw1e-2/acc/n}{5}
\pndef{e13d/cifar100-20t/lwf/shared/adamw1e-3-vs-adamw1e-2/acc/p}{0.301}
\pndef{e13d/cifar100-20t/lwf/shared/adamw1e-3-vs-adamw1e-2/acc/wins}{3/5}
\pndef{e13d/cifar100-20t/lwf/shared/adamw1e-3-vs-adamw1e-2/probe/ci}{[$-$0.5, $+$0.7]}
\pndef{e13d/cifar100-20t/lwf/shared/adamw1e-3-vs-adamw1e-2/probe/diff}{$+$0.1}
\pndef{e13d/cifar100-20t/lwf/shared/adamw1e-3-vs-adamw1e-2/probe/hw}{0.6}
\pndef{e13d/cifar100-20t/lwf/shared/adamw1e-3-vs-adamw1e-2/probe/n}{5}
\pndef{e13d/cifar100-20t/lwf/shared/adamw1e-3-vs-adamw1e-2/probe/p}{0.689}
\pndef{e13d/cifar100-20t/lwf/shared/adamw1e-3-vs-adamw1e-2/probe/wins}{4/5}
\pndef{e13d/cifar100-20t/lwf/shared/adamw1e-3-vs-adamw1e-4/acc/ci}{[$-$1.2, $+$1.6]}
\pndef{e13d/cifar100-20t/lwf/shared/adamw1e-3-vs-adamw1e-4/acc/diff}{$+$0.2}
\pndef{e13d/cifar100-20t/lwf/shared/adamw1e-3-vs-adamw1e-4/acc/hw}{1.4}
\pndef{e13d/cifar100-20t/lwf/shared/adamw1e-3-vs-adamw1e-4/acc/n}{5}
\pndef{e13d/cifar100-20t/lwf/shared/adamw1e-3-vs-adamw1e-4/acc/p}{0.775}
\pndef{e13d/cifar100-20t/lwf/shared/adamw1e-3-vs-adamw1e-4/acc/wins}{2/5}
\pndef{e13d/cifar100-20t/lwf/shared/adamw1e-3-vs-adamw1e-4/probe/ci}{[$-$0.4, $+$0.5]}
\pndef{e13d/cifar100-20t/lwf/shared/adamw1e-3-vs-adamw1e-4/probe/diff}{$+$0.1}
\pndef{e13d/cifar100-20t/lwf/shared/adamw1e-3-vs-adamw1e-4/probe/hw}{0.5}
\pndef{e13d/cifar100-20t/lwf/shared/adamw1e-3-vs-adamw1e-4/probe/n}{5}
\pndef{e13d/cifar100-20t/lwf/shared/adamw1e-3-vs-adamw1e-4/probe/p}{0.701}
\pndef{e13d/cifar100-20t/lwf/shared/adamw1e-3-vs-adamw1e-4/probe/wins}{4/5}
\pndef{e13d/cifar100-20t/lwf/shared/adamw1e-3-vs-sgd1e-4/acc/ci}{[$-$3.4, $+$1.7]}
\pndef{e13d/cifar100-20t/lwf/shared/adamw1e-3-vs-sgd1e-4/acc/diff}{$-$0.8}
\pndef{e13d/cifar100-20t/lwf/shared/adamw1e-3-vs-sgd1e-4/acc/hw}{2.6}
\pndef{e13d/cifar100-20t/lwf/shared/adamw1e-3-vs-sgd1e-4/acc/n}{5}
\pndef{e13d/cifar100-20t/lwf/shared/adamw1e-3-vs-sgd1e-4/acc/p}{0.416}
\pndef{e13d/cifar100-20t/lwf/shared/adamw1e-3-vs-sgd1e-4/acc/wins}{1/5}
\pndef{e13d/cifar100-20t/lwf/shared/adamw1e-3-vs-sgd1e-4/probe/ci}{[$+$1.4, $+$3.4]}
\pndef{e13d/cifar100-20t/lwf/shared/adamw1e-3-vs-sgd1e-4/probe/diff}{$+$2.4}
\pndef{e13d/cifar100-20t/lwf/shared/adamw1e-3-vs-sgd1e-4/probe/hw}{1.0}
\pndef{e13d/cifar100-20t/lwf/shared/adamw1e-3-vs-sgd1e-4/probe/n}{5}
\pndef{e13d/cifar100-20t/lwf/shared/adamw1e-3-vs-sgd1e-4/probe/p}{0.003}
\pndef{e13d/cifar100-20t/lwf/shared/adamw1e-3-vs-sgd1e-4/probe/wins}{5/5}
\pndef{e13d/cifar100-20t/lwf/shared/adamw1e-4-vs-adam0/acc/ci}{[0.0, $+$0.6]}
\pndef{e13d/cifar100-20t/lwf/shared/adamw1e-4-vs-adam0/acc/diff}{$+$0.3}
\pndef{e13d/cifar100-20t/lwf/shared/adamw1e-4-vs-adam0/acc/hw}{0.3}
\pndef{e13d/cifar100-20t/lwf/shared/adamw1e-4-vs-adam0/acc/n}{5}
\pndef{e13d/cifar100-20t/lwf/shared/adamw1e-4-vs-adam0/acc/p}{0.072}
\pndef{e13d/cifar100-20t/lwf/shared/adamw1e-4-vs-adam0/acc/wins}{4/5}
\pndef{e13d/cifar100-20t/lwf/shared/adamw1e-4-vs-adam0/probe/ci}{[$-$0.4, 0.0]}
\pndef{e13d/cifar100-20t/lwf/shared/adamw1e-4-vs-adam0/probe/diff}{$-$0.2}
\pndef{e13d/cifar100-20t/lwf/shared/adamw1e-4-vs-adam0/probe/hw}{0.2}
\pndef{e13d/cifar100-20t/lwf/shared/adamw1e-4-vs-adam0/probe/n}{5}
\pndef{e13d/cifar100-20t/lwf/shared/adamw1e-4-vs-adam0/probe/p}{0.055}
\pndef{e13d/cifar100-20t/lwf/shared/adamw1e-4-vs-adam0/probe/wins}{1/5}
\pndef{e13d/cifar100-20t/lwf/shared/adamw1e-4-vs-adaml21e-3/acc/ci}{[$+$45.4, $+$47.2]}
\pndef{e13d/cifar100-20t/lwf/shared/adamw1e-4-vs-adaml21e-3/acc/diff}{$+$46.3}
\pndef{e13d/cifar100-20t/lwf/shared/adamw1e-4-vs-adaml21e-3/acc/hw}{0.9}
\pndef{e13d/cifar100-20t/lwf/shared/adamw1e-4-vs-adaml21e-3/acc/n}{5}
\pndef{e13d/cifar100-20t/lwf/shared/adamw1e-4-vs-adaml21e-3/acc/p}{$<$0.001}
\pndef{e13d/cifar100-20t/lwf/shared/adamw1e-4-vs-adaml21e-3/acc/wins}{5/5}
\pndef{e13d/cifar100-20t/lwf/shared/adamw1e-4-vs-adaml21e-3/probe/ci}{[$+$20.1, $+$26.3]}
\pndef{e13d/cifar100-20t/lwf/shared/adamw1e-4-vs-adaml21e-3/probe/diff}{$+$23.2}
\pndef{e13d/cifar100-20t/lwf/shared/adamw1e-4-vs-adaml21e-3/probe/hw}{3.1}
\pndef{e13d/cifar100-20t/lwf/shared/adamw1e-4-vs-adaml21e-3/probe/n}{5}
\pndef{e13d/cifar100-20t/lwf/shared/adamw1e-4-vs-adaml21e-3/probe/p}{$<$0.001}
\pndef{e13d/cifar100-20t/lwf/shared/adamw1e-4-vs-adaml21e-3/probe/wins}{5/5}
\pndef{e13d/cifar100-20t/lwf/shared/adamw1e-4-vs-adaml21e-4/acc/ci}{[$+$13.7, $+$20.7]}
\pndef{e13d/cifar100-20t/lwf/shared/adamw1e-4-vs-adaml21e-4/acc/diff}{$+$17.2}
\pndef{e13d/cifar100-20t/lwf/shared/adamw1e-4-vs-adaml21e-4/acc/hw}{3.5}
\pndef{e13d/cifar100-20t/lwf/shared/adamw1e-4-vs-adaml21e-4/acc/n}{5}
\pndef{e13d/cifar100-20t/lwf/shared/adamw1e-4-vs-adaml21e-4/acc/p}{$<$0.001}
\pndef{e13d/cifar100-20t/lwf/shared/adamw1e-4-vs-adaml21e-4/acc/wins}{5/5}
\pndef{e13d/cifar100-20t/lwf/shared/adamw1e-4-vs-adaml21e-4/probe/ci}{[$+$2.2, $+$4.3]}
\pndef{e13d/cifar100-20t/lwf/shared/adamw1e-4-vs-adaml21e-4/probe/diff}{$+$3.2}
\pndef{e13d/cifar100-20t/lwf/shared/adamw1e-4-vs-adaml21e-4/probe/hw}{1.1}
\pndef{e13d/cifar100-20t/lwf/shared/adamw1e-4-vs-adaml21e-4/probe/n}{5}
\pndef{e13d/cifar100-20t/lwf/shared/adamw1e-4-vs-adaml21e-4/probe/p}{0.001}
\pndef{e13d/cifar100-20t/lwf/shared/adamw1e-4-vs-adaml21e-4/probe/wins}{5/5}
\pndef{e13d/cifar100-20t/lwf/shared/adamw1e-4-vs-adaml21e-5/acc/ci}{[$+$6.5, $+$8.0]}
\pndef{e13d/cifar100-20t/lwf/shared/adamw1e-4-vs-adaml21e-5/acc/diff}{$+$7.2}
\pndef{e13d/cifar100-20t/lwf/shared/adamw1e-4-vs-adaml21e-5/acc/hw}{0.8}
\pndef{e13d/cifar100-20t/lwf/shared/adamw1e-4-vs-adaml21e-5/acc/n}{5}
\pndef{e13d/cifar100-20t/lwf/shared/adamw1e-4-vs-adaml21e-5/acc/p}{$<$0.001}
\pndef{e13d/cifar100-20t/lwf/shared/adamw1e-4-vs-adaml21e-5/acc/wins}{5/5}
\pndef{e13d/cifar100-20t/lwf/shared/adamw1e-4-vs-adaml21e-5/probe/ci}{[$+$0.5, $+$1.2]}
\pndef{e13d/cifar100-20t/lwf/shared/adamw1e-4-vs-adaml21e-5/probe/diff}{$+$0.8}
\pndef{e13d/cifar100-20t/lwf/shared/adamw1e-4-vs-adaml21e-5/probe/hw}{0.4}
\pndef{e13d/cifar100-20t/lwf/shared/adamw1e-4-vs-adaml21e-5/probe/n}{5}
\pndef{e13d/cifar100-20t/lwf/shared/adamw1e-4-vs-adaml21e-5/probe/p}{0.003}
\pndef{e13d/cifar100-20t/lwf/shared/adamw1e-4-vs-adaml21e-5/probe/wins}{5/5}
\pndef{e13d/cifar100-20t/lwf/shared/adamw1e-4-vs-adaml23e-5/acc/ci}{[$+$7.3, $+$13.0]}
\pndef{e13d/cifar100-20t/lwf/shared/adamw1e-4-vs-adaml23e-5/acc/diff}{$+$10.2}
\pndef{e13d/cifar100-20t/lwf/shared/adamw1e-4-vs-adaml23e-5/acc/hw}{2.8}
\pndef{e13d/cifar100-20t/lwf/shared/adamw1e-4-vs-adaml23e-5/acc/n}{5}
\pndef{e13d/cifar100-20t/lwf/shared/adamw1e-4-vs-adaml23e-5/acc/p}{$<$0.001}
\pndef{e13d/cifar100-20t/lwf/shared/adamw1e-4-vs-adaml23e-5/acc/wins}{5/5}
\pndef{e13d/cifar100-20t/lwf/shared/adamw1e-4-vs-adaml23e-5/probe/ci}{[$+$0.6, $+$2.8]}
\pndef{e13d/cifar100-20t/lwf/shared/adamw1e-4-vs-adaml23e-5/probe/diff}{$+$1.7}
\pndef{e13d/cifar100-20t/lwf/shared/adamw1e-4-vs-adaml23e-5/probe/hw}{1.1}
\pndef{e13d/cifar100-20t/lwf/shared/adamw1e-4-vs-adaml23e-5/probe/n}{5}
\pndef{e13d/cifar100-20t/lwf/shared/adamw1e-4-vs-adaml23e-5/probe/p}{0.012}
\pndef{e13d/cifar100-20t/lwf/shared/adamw1e-4-vs-adaml23e-5/probe/wins}{5/5}
\pndef{e13d/cifar100-20t/lwf/shared/adamw1e-4-vs-adaml25e-4/acc/ci}{[$+$39.5, $+$46.9]}
\pndef{e13d/cifar100-20t/lwf/shared/adamw1e-4-vs-adaml25e-4/acc/diff}{$+$43.2}
\pndef{e13d/cifar100-20t/lwf/shared/adamw1e-4-vs-adaml25e-4/acc/hw}{3.7}
\pndef{e13d/cifar100-20t/lwf/shared/adamw1e-4-vs-adaml25e-4/acc/n}{5}
\pndef{e13d/cifar100-20t/lwf/shared/adamw1e-4-vs-adaml25e-4/acc/p}{$<$0.001}
\pndef{e13d/cifar100-20t/lwf/shared/adamw1e-4-vs-adaml25e-4/acc/wins}{5/5}
\pndef{e13d/cifar100-20t/lwf/shared/adamw1e-4-vs-adaml25e-4/probe/ci}{[$+$12.2, $+$21.9]}
\pndef{e13d/cifar100-20t/lwf/shared/adamw1e-4-vs-adaml25e-4/probe/diff}{$+$17.1}
\pndef{e13d/cifar100-20t/lwf/shared/adamw1e-4-vs-adaml25e-4/probe/hw}{4.8}
\pndef{e13d/cifar100-20t/lwf/shared/adamw1e-4-vs-adaml25e-4/probe/n}{5}
\pndef{e13d/cifar100-20t/lwf/shared/adamw1e-4-vs-adaml25e-4/probe/p}{$<$0.001}
\pndef{e13d/cifar100-20t/lwf/shared/adamw1e-4-vs-adaml25e-4/probe/wins}{5/5}
\pndef{e13d/cifar100-20t/lwf/shared/adamw1e-4-vs-adamw0.05/acc/ci}{[$+$0.1, $+$2.3]}
\pndef{e13d/cifar100-20t/lwf/shared/adamw1e-4-vs-adamw0.05/acc/diff}{$+$1.2}
\pndef{e13d/cifar100-20t/lwf/shared/adamw1e-4-vs-adamw0.05/acc/hw}{1.1}
\pndef{e13d/cifar100-20t/lwf/shared/adamw1e-4-vs-adamw0.05/acc/n}{5}
\pndef{e13d/cifar100-20t/lwf/shared/adamw1e-4-vs-adamw0.05/acc/p}{0.041}
\pndef{e13d/cifar100-20t/lwf/shared/adamw1e-4-vs-adamw0.05/acc/wins}{5/5}
\pndef{e13d/cifar100-20t/lwf/shared/adamw1e-4-vs-adamw0.05/probe/ci}{[$-$0.3, $+$0.3]}
\pndef{e13d/cifar100-20t/lwf/shared/adamw1e-4-vs-adamw0.05/probe/diff}{0.0}
\pndef{e13d/cifar100-20t/lwf/shared/adamw1e-4-vs-adamw0.05/probe/hw}{0.3}
\pndef{e13d/cifar100-20t/lwf/shared/adamw1e-4-vs-adamw0.05/probe/n}{5}
\pndef{e13d/cifar100-20t/lwf/shared/adamw1e-4-vs-adamw0.05/probe/p}{0.724}
\pndef{e13d/cifar100-20t/lwf/shared/adamw1e-4-vs-adamw0.05/probe/wins}{3/5}
\pndef{e13d/cifar100-20t/lwf/shared/adamw1e-4-vs-adamw0.1/acc/ci}{[$+$0.3, $+$3.2]}
\pndef{e13d/cifar100-20t/lwf/shared/adamw1e-4-vs-adamw0.1/acc/diff}{$+$1.7}
\pndef{e13d/cifar100-20t/lwf/shared/adamw1e-4-vs-adamw0.1/acc/hw}{1.5}
\pndef{e13d/cifar100-20t/lwf/shared/adamw1e-4-vs-adamw0.1/acc/n}{5}
\pndef{e13d/cifar100-20t/lwf/shared/adamw1e-4-vs-adamw0.1/acc/p}{0.031}
\pndef{e13d/cifar100-20t/lwf/shared/adamw1e-4-vs-adamw0.1/acc/wins}{5/5}
\pndef{e13d/cifar100-20t/lwf/shared/adamw1e-4-vs-adamw0.1/probe/ci}{[$-$0.3, $+$0.4]}
\pndef{e13d/cifar100-20t/lwf/shared/adamw1e-4-vs-adamw0.1/probe/diff}{$+$0.1}
\pndef{e13d/cifar100-20t/lwf/shared/adamw1e-4-vs-adamw0.1/probe/hw}{0.3}
\pndef{e13d/cifar100-20t/lwf/shared/adamw1e-4-vs-adamw0.1/probe/n}{5}
\pndef{e13d/cifar100-20t/lwf/shared/adamw1e-4-vs-adamw0.1/probe/p}{0.571}
\pndef{e13d/cifar100-20t/lwf/shared/adamw1e-4-vs-adamw0.1/probe/wins}{2/5}
\pndef{e13d/cifar100-20t/lwf/shared/adamw1e-4-vs-adamw1e-2/acc/ci}{[$-$0.8, $+$1.8]}
\pndef{e13d/cifar100-20t/lwf/shared/adamw1e-4-vs-adamw1e-2/acc/diff}{$+$0.5}
\pndef{e13d/cifar100-20t/lwf/shared/adamw1e-4-vs-adamw1e-2/acc/hw}{1.3}
\pndef{e13d/cifar100-20t/lwf/shared/adamw1e-4-vs-adamw1e-2/acc/n}{5}
\pndef{e13d/cifar100-20t/lwf/shared/adamw1e-4-vs-adamw1e-2/acc/p}{0.355}
\pndef{e13d/cifar100-20t/lwf/shared/adamw1e-4-vs-adamw1e-2/acc/wins}{3/5}
\pndef{e13d/cifar100-20t/lwf/shared/adamw1e-4-vs-adamw1e-2/probe/ci}{[$-$0.2, $+$0.3]}
\pndef{e13d/cifar100-20t/lwf/shared/adamw1e-4-vs-adamw1e-2/probe/diff}{0.0}
\pndef{e13d/cifar100-20t/lwf/shared/adamw1e-4-vs-adamw1e-2/probe/hw}{0.3}
\pndef{e13d/cifar100-20t/lwf/shared/adamw1e-4-vs-adamw1e-2/probe/n}{5}
\pndef{e13d/cifar100-20t/lwf/shared/adamw1e-4-vs-adamw1e-2/probe/p}{0.788}
\pndef{e13d/cifar100-20t/lwf/shared/adamw1e-4-vs-adamw1e-2/probe/wins}{2/5}
\pndef{e13d/cifar100-20t/lwf/shared/adamw1e-4-vs-adamw1e-3/acc/ci}{[$-$1.6, $+$1.2]}
\pndef{e13d/cifar100-20t/lwf/shared/adamw1e-4-vs-adamw1e-3/acc/diff}{$-$0.2}
\pndef{e13d/cifar100-20t/lwf/shared/adamw1e-4-vs-adamw1e-3/acc/hw}{1.4}
\pndef{e13d/cifar100-20t/lwf/shared/adamw1e-4-vs-adamw1e-3/acc/n}{5}
\pndef{e13d/cifar100-20t/lwf/shared/adamw1e-4-vs-adamw1e-3/acc/p}{0.775}
\pndef{e13d/cifar100-20t/lwf/shared/adamw1e-4-vs-adamw1e-3/acc/wins}{3/5}
\pndef{e13d/cifar100-20t/lwf/shared/adamw1e-4-vs-adamw1e-3/probe/ci}{[$-$0.5, $+$0.4]}
\pndef{e13d/cifar100-20t/lwf/shared/adamw1e-4-vs-adamw1e-3/probe/diff}{$-$0.1}
\pndef{e13d/cifar100-20t/lwf/shared/adamw1e-4-vs-adamw1e-3/probe/hw}{0.5}
\pndef{e13d/cifar100-20t/lwf/shared/adamw1e-4-vs-adamw1e-3/probe/n}{5}
\pndef{e13d/cifar100-20t/lwf/shared/adamw1e-4-vs-adamw1e-3/probe/p}{0.701}
\pndef{e13d/cifar100-20t/lwf/shared/adamw1e-4-vs-adamw1e-3/probe/wins}{1/5}
\pndef{e13d/cifar100-20t/lwf/shared/adamw1e-4-vs-sgd1e-4/acc/ci}{[$-$2.4, $+$0.4]}
\pndef{e13d/cifar100-20t/lwf/shared/adamw1e-4-vs-sgd1e-4/acc/diff}{$-$1.0}
\pndef{e13d/cifar100-20t/lwf/shared/adamw1e-4-vs-sgd1e-4/acc/hw}{1.4}
\pndef{e13d/cifar100-20t/lwf/shared/adamw1e-4-vs-sgd1e-4/acc/n}{5}
\pndef{e13d/cifar100-20t/lwf/shared/adamw1e-4-vs-sgd1e-4/acc/p}{0.119}
\pndef{e13d/cifar100-20t/lwf/shared/adamw1e-4-vs-sgd1e-4/acc/wins}{1/5}
\pndef{e13d/cifar100-20t/lwf/shared/adamw1e-4-vs-sgd1e-4/probe/ci}{[$+$1.5, $+$3.2]}
\pndef{e13d/cifar100-20t/lwf/shared/adamw1e-4-vs-sgd1e-4/probe/diff}{$+$2.3}
\pndef{e13d/cifar100-20t/lwf/shared/adamw1e-4-vs-sgd1e-4/probe/hw}{0.8}
\pndef{e13d/cifar100-20t/lwf/shared/adamw1e-4-vs-sgd1e-4/probe/n}{5}
\pndef{e13d/cifar100-20t/lwf/shared/adamw1e-4-vs-sgd1e-4/probe/p}{0.001}
\pndef{e13d/cifar100-20t/lwf/shared/adamw1e-4-vs-sgd1e-4/probe/wins}{5/5}
\pndef{e13d/cifar100-20t/lwf/shared_reinit/adaml21e-4-vs-adam0/acc/ci}{[$-$8.7, $-$4.4]}
\pndef{e13d/cifar100-20t/lwf/shared_reinit/adaml21e-4-vs-adam0/acc/diff}{$-$6.5}
\pndef{e13d/cifar100-20t/lwf/shared_reinit/adaml21e-4-vs-adam0/acc/hw}{2.2}
\pndef{e13d/cifar100-20t/lwf/shared_reinit/adaml21e-4-vs-adam0/acc/n}{5}
\pndef{e13d/cifar100-20t/lwf/shared_reinit/adaml21e-4-vs-adam0/acc/p}{0.001}
\pndef{e13d/cifar100-20t/lwf/shared_reinit/adaml21e-4-vs-adam0/acc/wins}{0/5}
\pndef{e13d/cifar100-20t/lwf/shared_reinit/adaml21e-4-vs-adam0/probe/ci}{[$-$2.0, $-$0.6]}
\pndef{e13d/cifar100-20t/lwf/shared_reinit/adaml21e-4-vs-adam0/probe/diff}{$-$1.3}
\pndef{e13d/cifar100-20t/lwf/shared_reinit/adaml21e-4-vs-adam0/probe/hw}{0.7}
\pndef{e13d/cifar100-20t/lwf/shared_reinit/adaml21e-4-vs-adam0/probe/n}{5}
\pndef{e13d/cifar100-20t/lwf/shared_reinit/adaml21e-4-vs-adam0/probe/p}{0.006}
\pndef{e13d/cifar100-20t/lwf/shared_reinit/adaml21e-4-vs-adam0/probe/wins}{0/5}
\pndef{e13d/cifar100-20t/lwf/shared_reinit/adaml21e-4-vs-adaml25e-4/acc/ci}{[$+$24.8, $+$33.7]}
\pndef{e13d/cifar100-20t/lwf/shared_reinit/adaml21e-4-vs-adaml25e-4/acc/diff}{$+$29.2}
\pndef{e13d/cifar100-20t/lwf/shared_reinit/adaml21e-4-vs-adaml25e-4/acc/hw}{4.4}
\pndef{e13d/cifar100-20t/lwf/shared_reinit/adaml21e-4-vs-adaml25e-4/acc/n}{5}
\pndef{e13d/cifar100-20t/lwf/shared_reinit/adaml21e-4-vs-adaml25e-4/acc/p}{$<$0.001}
\pndef{e13d/cifar100-20t/lwf/shared_reinit/adaml21e-4-vs-adaml25e-4/acc/wins}{5/5}
\pndef{e13d/cifar100-20t/lwf/shared_reinit/adaml21e-4-vs-adaml25e-4/probe/ci}{[$+$5.6, $+$11.6]}
\pndef{e13d/cifar100-20t/lwf/shared_reinit/adaml21e-4-vs-adaml25e-4/probe/diff}{$+$8.6}
\pndef{e13d/cifar100-20t/lwf/shared_reinit/adaml21e-4-vs-adaml25e-4/probe/hw}{3.0}
\pndef{e13d/cifar100-20t/lwf/shared_reinit/adaml21e-4-vs-adaml25e-4/probe/n}{5}
\pndef{e13d/cifar100-20t/lwf/shared_reinit/adaml21e-4-vs-adaml25e-4/probe/p}{0.001}
\pndef{e13d/cifar100-20t/lwf/shared_reinit/adaml21e-4-vs-adaml25e-4/probe/wins}{5/5}
\pndef{e13d/cifar100-20t/lwf/shared_reinit/adaml25e-4-vs-adam0/acc/ci}{[$-$42.2, $-$29.4]}
\pndef{e13d/cifar100-20t/lwf/shared_reinit/adaml25e-4-vs-adam0/acc/diff}{$-$35.8}
\pndef{e13d/cifar100-20t/lwf/shared_reinit/adaml25e-4-vs-adam0/acc/hw}{6.4}
\pndef{e13d/cifar100-20t/lwf/shared_reinit/adaml25e-4-vs-adam0/acc/n}{5}
\pndef{e13d/cifar100-20t/lwf/shared_reinit/adaml25e-4-vs-adam0/acc/p}{$<$0.001}
\pndef{e13d/cifar100-20t/lwf/shared_reinit/adaml25e-4-vs-adam0/acc/wins}{0/5}
\pndef{e13d/cifar100-20t/lwf/shared_reinit/adaml25e-4-vs-adam0/probe/ci}{[$-$13.4, $-$6.4]}
\pndef{e13d/cifar100-20t/lwf/shared_reinit/adaml25e-4-vs-adam0/probe/diff}{$-$9.9}
\pndef{e13d/cifar100-20t/lwf/shared_reinit/adaml25e-4-vs-adam0/probe/hw}{3.5}
\pndef{e13d/cifar100-20t/lwf/shared_reinit/adaml25e-4-vs-adam0/probe/n}{5}
\pndef{e13d/cifar100-20t/lwf/shared_reinit/adaml25e-4-vs-adam0/probe/p}{0.001}
\pndef{e13d/cifar100-20t/lwf/shared_reinit/adaml25e-4-vs-adam0/probe/wins}{0/5}
\pndef{e13d/cifar100-20t/lwf/shared_reinit/adaml25e-4-vs-adaml21e-4/acc/ci}{[$-$33.7, $-$24.8]}
\pndef{e13d/cifar100-20t/lwf/shared_reinit/adaml25e-4-vs-adaml21e-4/acc/diff}{$-$29.2}
\pndef{e13d/cifar100-20t/lwf/shared_reinit/adaml25e-4-vs-adaml21e-4/acc/hw}{4.4}
\pndef{e13d/cifar100-20t/lwf/shared_reinit/adaml25e-4-vs-adaml21e-4/acc/n}{5}
\pndef{e13d/cifar100-20t/lwf/shared_reinit/adaml25e-4-vs-adaml21e-4/acc/p}{$<$0.001}
\pndef{e13d/cifar100-20t/lwf/shared_reinit/adaml25e-4-vs-adaml21e-4/acc/wins}{0/5}
\pndef{e13d/cifar100-20t/lwf/shared_reinit/adaml25e-4-vs-adaml21e-4/probe/ci}{[$-$11.6, $-$5.6]}
\pndef{e13d/cifar100-20t/lwf/shared_reinit/adaml25e-4-vs-adaml21e-4/probe/diff}{$-$8.6}
\pndef{e13d/cifar100-20t/lwf/shared_reinit/adaml25e-4-vs-adaml21e-4/probe/hw}{3.0}
\pndef{e13d/cifar100-20t/lwf/shared_reinit/adaml25e-4-vs-adaml21e-4/probe/n}{5}
\pndef{e13d/cifar100-20t/lwf/shared_reinit/adaml25e-4-vs-adaml21e-4/probe/p}{0.001}
\pndef{e13d/cifar100-20t/lwf/shared_reinit/adaml25e-4-vs-adaml21e-4/probe/wins}{0/5}
\pndef{e13d/cifar100-20t/uniform/separate/adaml21e-4-vs-adam0/acc/ci}{[$-$10.5, $+$2.4]}
\pndef{e13d/cifar100-20t/uniform/separate/adaml21e-4-vs-adam0/acc/diff}{$-$4.0}
\pndef{e13d/cifar100-20t/uniform/separate/adaml21e-4-vs-adam0/acc/hw}{6.5}
\pndef{e13d/cifar100-20t/uniform/separate/adaml21e-4-vs-adam0/acc/n}{5}
\pndef{e13d/cifar100-20t/uniform/separate/adaml21e-4-vs-adam0/acc/p}{0.160}
\pndef{e13d/cifar100-20t/uniform/separate/adaml21e-4-vs-adam0/acc/wins}{1/5}
\pndef{e13d/cifar100-20t/uniform/separate/adaml21e-4-vs-adam0/probe/ci}{[$-$5.5, $-$3.8]}
\pndef{e13d/cifar100-20t/uniform/separate/adaml21e-4-vs-adam0/probe/diff}{$-$4.6}
\pndef{e13d/cifar100-20t/uniform/separate/adaml21e-4-vs-adam0/probe/hw}{0.8}
\pndef{e13d/cifar100-20t/uniform/separate/adaml21e-4-vs-adam0/probe/n}{5}
\pndef{e13d/cifar100-20t/uniform/separate/adaml21e-4-vs-adam0/probe/p}{$<$0.001}
\pndef{e13d/cifar100-20t/uniform/separate/adaml21e-4-vs-adam0/probe/wins}{0/5}
\pndef{e13d/cifar100-20t/uniform/separate/adaml21e-4-vs-adaml25e-4/acc/ci}{[$+$0.1, $+$1.4]}
\pndef{e13d/cifar100-20t/uniform/separate/adaml21e-4-vs-adaml25e-4/acc/diff}{$+$0.7}
\pndef{e13d/cifar100-20t/uniform/separate/adaml21e-4-vs-adaml25e-4/acc/hw}{0.7}
\pndef{e13d/cifar100-20t/uniform/separate/adaml21e-4-vs-adaml25e-4/acc/n}{5}
\pndef{e13d/cifar100-20t/uniform/separate/adaml21e-4-vs-adaml25e-4/acc/p}{0.041}
\pndef{e13d/cifar100-20t/uniform/separate/adaml21e-4-vs-adaml25e-4/acc/wins}{4/5}
\pndef{e13d/cifar100-20t/uniform/separate/adaml21e-4-vs-adaml25e-4/probe/ci}{[$+$3.0, $+$5.7]}
\pndef{e13d/cifar100-20t/uniform/separate/adaml21e-4-vs-adaml25e-4/probe/diff}{$+$4.4}
\pndef{e13d/cifar100-20t/uniform/separate/adaml21e-4-vs-adaml25e-4/probe/hw}{1.3}
\pndef{e13d/cifar100-20t/uniform/separate/adaml21e-4-vs-adaml25e-4/probe/n}{5}
\pndef{e13d/cifar100-20t/uniform/separate/adaml21e-4-vs-adaml25e-4/probe/p}{$<$0.001}
\pndef{e13d/cifar100-20t/uniform/separate/adaml21e-4-vs-adaml25e-4/probe/wins}{5/5}
\pndef{e13d/cifar100-20t/uniform/separate/adaml21e-4-vs-adaml2masked5e-4/acc/ci}{[$-$2.5, $+$1.8]}
\pndef{e13d/cifar100-20t/uniform/separate/adaml21e-4-vs-adaml2masked5e-4/acc/diff}{$-$0.3}
\pndef{e13d/cifar100-20t/uniform/separate/adaml21e-4-vs-adaml2masked5e-4/acc/hw}{2.1}
\pndef{e13d/cifar100-20t/uniform/separate/adaml21e-4-vs-adaml2masked5e-4/acc/n}{5}
\pndef{e13d/cifar100-20t/uniform/separate/adaml21e-4-vs-adaml2masked5e-4/acc/p}{0.696}
\pndef{e13d/cifar100-20t/uniform/separate/adaml21e-4-vs-adaml2masked5e-4/acc/wins}{1/5}
\pndef{e13d/cifar100-20t/uniform/separate/adaml21e-4-vs-adaml2masked5e-4/probe/ci}{[$-$0.5, $+$2.1]}
\pndef{e13d/cifar100-20t/uniform/separate/adaml21e-4-vs-adaml2masked5e-4/probe/diff}{$+$0.8}
\pndef{e13d/cifar100-20t/uniform/separate/adaml21e-4-vs-adaml2masked5e-4/probe/hw}{1.3}
\pndef{e13d/cifar100-20t/uniform/separate/adaml21e-4-vs-adaml2masked5e-4/probe/n}{5}
\pndef{e13d/cifar100-20t/uniform/separate/adaml21e-4-vs-adaml2masked5e-4/probe/p}{0.161}
\pndef{e13d/cifar100-20t/uniform/separate/adaml21e-4-vs-adaml2masked5e-4/probe/wins}{4/5}
\pndef{e13d/cifar100-20t/uniform/separate/adaml21e-4-vs-adamw0.05/acc/ci}{[$-$7.6, $+$3.0]}
\pndef{e13d/cifar100-20t/uniform/separate/adaml21e-4-vs-adamw0.05/acc/diff}{$-$2.3}
\pndef{e13d/cifar100-20t/uniform/separate/adaml21e-4-vs-adamw0.05/acc/hw}{5.3}
\pndef{e13d/cifar100-20t/uniform/separate/adaml21e-4-vs-adamw0.05/acc/n}{5}
\pndef{e13d/cifar100-20t/uniform/separate/adaml21e-4-vs-adamw0.05/acc/p}{0.298}
\pndef{e13d/cifar100-20t/uniform/separate/adaml21e-4-vs-adamw0.05/acc/wins}{1/5}
\pndef{e13d/cifar100-20t/uniform/separate/adaml21e-4-vs-adamw0.05/probe/ci}{[$-$5.4, $-$2.6]}
\pndef{e13d/cifar100-20t/uniform/separate/adaml21e-4-vs-adamw0.05/probe/diff}{$-$4.0}
\pndef{e13d/cifar100-20t/uniform/separate/adaml21e-4-vs-adamw0.05/probe/hw}{1.4}
\pndef{e13d/cifar100-20t/uniform/separate/adaml21e-4-vs-adamw0.05/probe/n}{5}
\pndef{e13d/cifar100-20t/uniform/separate/adaml21e-4-vs-adamw0.05/probe/p}{0.001}
\pndef{e13d/cifar100-20t/uniform/separate/adaml21e-4-vs-adamw0.05/probe/wins}{0/5}
\pndef{e13d/cifar100-20t/uniform/separate/adaml21e-4-vs-sgd1e-4/acc/ci}{[$-$21.3, $-$13.0]}
\pndef{e13d/cifar100-20t/uniform/separate/adaml21e-4-vs-sgd1e-4/acc/diff}{$-$17.2}
\pndef{e13d/cifar100-20t/uniform/separate/adaml21e-4-vs-sgd1e-4/acc/hw}{4.1}
\pndef{e13d/cifar100-20t/uniform/separate/adaml21e-4-vs-sgd1e-4/acc/n}{5}
\pndef{e13d/cifar100-20t/uniform/separate/adaml21e-4-vs-sgd1e-4/acc/p}{$<$0.001}
\pndef{e13d/cifar100-20t/uniform/separate/adaml21e-4-vs-sgd1e-4/acc/wins}{0/5}
\pndef{e13d/cifar100-20t/uniform/separate/adaml21e-4-vs-sgd1e-4/probe/ci}{[$-$8.0, $-$4.1]}
\pndef{e13d/cifar100-20t/uniform/separate/adaml21e-4-vs-sgd1e-4/probe/diff}{$-$6.1}
\pndef{e13d/cifar100-20t/uniform/separate/adaml21e-4-vs-sgd1e-4/probe/hw}{2.0}
\pndef{e13d/cifar100-20t/uniform/separate/adaml21e-4-vs-sgd1e-4/probe/n}{5}
\pndef{e13d/cifar100-20t/uniform/separate/adaml21e-4-vs-sgd1e-4/probe/p}{0.001}
\pndef{e13d/cifar100-20t/uniform/separate/adaml21e-4-vs-sgd1e-4/probe/wins}{0/5}
\pndef{e13d/cifar100-20t/uniform/separate/adaml25e-4-vs-adam0/acc/ci}{[$-$10.8, $+$1.3]}
\pndef{e13d/cifar100-20t/uniform/separate/adaml25e-4-vs-adam0/acc/diff}{$-$4.8}
\pndef{e13d/cifar100-20t/uniform/separate/adaml25e-4-vs-adam0/acc/hw}{6.0}
\pndef{e13d/cifar100-20t/uniform/separate/adaml25e-4-vs-adam0/acc/n}{5}
\pndef{e13d/cifar100-20t/uniform/separate/adaml25e-4-vs-adam0/acc/p}{0.094}
\pndef{e13d/cifar100-20t/uniform/separate/adaml25e-4-vs-adam0/acc/wins}{1/5}
\pndef{e13d/cifar100-20t/uniform/separate/adaml25e-4-vs-adam0/probe/ci}{[$-$10.4, $-$7.7]}
\pndef{e13d/cifar100-20t/uniform/separate/adaml25e-4-vs-adam0/probe/diff}{$-$9.0}
\pndef{e13d/cifar100-20t/uniform/separate/adaml25e-4-vs-adam0/probe/hw}{1.4}
\pndef{e13d/cifar100-20t/uniform/separate/adaml25e-4-vs-adam0/probe/n}{5}
\pndef{e13d/cifar100-20t/uniform/separate/adaml25e-4-vs-adam0/probe/p}{$<$0.001}
\pndef{e13d/cifar100-20t/uniform/separate/adaml25e-4-vs-adam0/probe/wins}{0/5}
\pndef{e13d/cifar100-20t/uniform/separate/adaml25e-4-vs-adaml21e-4/acc/ci}{[$-$1.4, $-$0.1]}
\pndef{e13d/cifar100-20t/uniform/separate/adaml25e-4-vs-adaml21e-4/acc/diff}{$-$0.7}
\pndef{e13d/cifar100-20t/uniform/separate/adaml25e-4-vs-adaml21e-4/acc/hw}{0.7}
\pndef{e13d/cifar100-20t/uniform/separate/adaml25e-4-vs-adaml21e-4/acc/n}{5}
\pndef{e13d/cifar100-20t/uniform/separate/adaml25e-4-vs-adaml21e-4/acc/p}{0.041}
\pndef{e13d/cifar100-20t/uniform/separate/adaml25e-4-vs-adaml21e-4/acc/wins}{1/5}
\pndef{e13d/cifar100-20t/uniform/separate/adaml25e-4-vs-adaml21e-4/probe/ci}{[$-$5.7, $-$3.0]}
\pndef{e13d/cifar100-20t/uniform/separate/adaml25e-4-vs-adaml21e-4/probe/diff}{$-$4.4}
\pndef{e13d/cifar100-20t/uniform/separate/adaml25e-4-vs-adaml21e-4/probe/hw}{1.3}
\pndef{e13d/cifar100-20t/uniform/separate/adaml25e-4-vs-adaml21e-4/probe/n}{5}
\pndef{e13d/cifar100-20t/uniform/separate/adaml25e-4-vs-adaml21e-4/probe/p}{$<$0.001}
\pndef{e13d/cifar100-20t/uniform/separate/adaml25e-4-vs-adaml21e-4/probe/wins}{0/5}
\pndef{e13d/cifar100-20t/uniform/separate/adaml25e-4-vs-adaml2masked5e-4/acc/ci}{[$-$3.1, $+$1.0]}
\pndef{e13d/cifar100-20t/uniform/separate/adaml25e-4-vs-adaml2masked5e-4/acc/diff}{$-$1.1}
\pndef{e13d/cifar100-20t/uniform/separate/adaml25e-4-vs-adaml2masked5e-4/acc/hw}{2.0}
\pndef{e13d/cifar100-20t/uniform/separate/adaml25e-4-vs-adaml2masked5e-4/acc/n}{5}
\pndef{e13d/cifar100-20t/uniform/separate/adaml25e-4-vs-adaml2masked5e-4/acc/p}{0.217}
\pndef{e13d/cifar100-20t/uniform/separate/adaml25e-4-vs-adaml2masked5e-4/acc/wins}{1/5}
\pndef{e13d/cifar100-20t/uniform/separate/adaml25e-4-vs-adaml2masked5e-4/probe/ci}{[$-$5.0, $-$2.1]}
\pndef{e13d/cifar100-20t/uniform/separate/adaml25e-4-vs-adaml2masked5e-4/probe/diff}{$-$3.6}
\pndef{e13d/cifar100-20t/uniform/separate/adaml25e-4-vs-adaml2masked5e-4/probe/hw}{1.4}
\pndef{e13d/cifar100-20t/uniform/separate/adaml25e-4-vs-adaml2masked5e-4/probe/n}{5}
\pndef{e13d/cifar100-20t/uniform/separate/adaml25e-4-vs-adaml2masked5e-4/probe/p}{0.002}
\pndef{e13d/cifar100-20t/uniform/separate/adaml25e-4-vs-adaml2masked5e-4/probe/wins}{0/5}
\pndef{e13d/cifar100-20t/uniform/separate/adaml25e-4-vs-adamw0.05/acc/ci}{[$-$8.2, $+$2.1]}
\pndef{e13d/cifar100-20t/uniform/separate/adaml25e-4-vs-adamw0.05/acc/diff}{$-$3.0}
\pndef{e13d/cifar100-20t/uniform/separate/adaml25e-4-vs-adamw0.05/acc/hw}{5.1}
\pndef{e13d/cifar100-20t/uniform/separate/adaml25e-4-vs-adamw0.05/acc/n}{5}
\pndef{e13d/cifar100-20t/uniform/separate/adaml25e-4-vs-adamw0.05/acc/p}{0.177}
\pndef{e13d/cifar100-20t/uniform/separate/adaml25e-4-vs-adamw0.05/acc/wins}{1/5}
\pndef{e13d/cifar100-20t/uniform/separate/adaml25e-4-vs-adamw0.05/probe/ci}{[$-$9.5, $-$7.2]}
\pndef{e13d/cifar100-20t/uniform/separate/adaml25e-4-vs-adamw0.05/probe/diff}{$-$8.4}
\pndef{e13d/cifar100-20t/uniform/separate/adaml25e-4-vs-adamw0.05/probe/hw}{1.1}
\pndef{e13d/cifar100-20t/uniform/separate/adaml25e-4-vs-adamw0.05/probe/n}{5}
\pndef{e13d/cifar100-20t/uniform/separate/adaml25e-4-vs-adamw0.05/probe/p}{$<$0.001}
\pndef{e13d/cifar100-20t/uniform/separate/adaml25e-4-vs-adamw0.05/probe/wins}{0/5}
\pndef{e13d/cifar100-20t/uniform/separate/adaml25e-4-vs-sgd1e-4/acc/ci}{[$-$22.2, $-$13.6]}
\pndef{e13d/cifar100-20t/uniform/separate/adaml25e-4-vs-sgd1e-4/acc/diff}{$-$17.9}
\pndef{e13d/cifar100-20t/uniform/separate/adaml25e-4-vs-sgd1e-4/acc/hw}{4.3}
\pndef{e13d/cifar100-20t/uniform/separate/adaml25e-4-vs-sgd1e-4/acc/n}{5}
\pndef{e13d/cifar100-20t/uniform/separate/adaml25e-4-vs-sgd1e-4/acc/p}{$<$0.001}
\pndef{e13d/cifar100-20t/uniform/separate/adaml25e-4-vs-sgd1e-4/acc/wins}{0/5}
\pndef{e13d/cifar100-20t/uniform/separate/adaml25e-4-vs-sgd1e-4/probe/ci}{[$-$12.7, $-$8.1]}
\pndef{e13d/cifar100-20t/uniform/separate/adaml25e-4-vs-sgd1e-4/probe/diff}{$-$10.4}
\pndef{e13d/cifar100-20t/uniform/separate/adaml25e-4-vs-sgd1e-4/probe/hw}{2.3}
\pndef{e13d/cifar100-20t/uniform/separate/adaml25e-4-vs-sgd1e-4/probe/n}{5}
\pndef{e13d/cifar100-20t/uniform/separate/adaml25e-4-vs-sgd1e-4/probe/p}{$<$0.001}
\pndef{e13d/cifar100-20t/uniform/separate/adaml25e-4-vs-sgd1e-4/probe/wins}{0/5}
\pndef{e13d/cifar100-20t/uniform/separate/adaml2masked5e-4-vs-adam0/acc/ci}{[$-$8.8, $+$1.4]}
\pndef{e13d/cifar100-20t/uniform/separate/adaml2masked5e-4-vs-adam0/acc/diff}{$-$3.7}
\pndef{e13d/cifar100-20t/uniform/separate/adaml2masked5e-4-vs-adam0/acc/hw}{5.1}
\pndef{e13d/cifar100-20t/uniform/separate/adaml2masked5e-4-vs-adam0/acc/n}{5}
\pndef{e13d/cifar100-20t/uniform/separate/adaml2masked5e-4-vs-adam0/acc/p}{0.113}
\pndef{e13d/cifar100-20t/uniform/separate/adaml2masked5e-4-vs-adam0/acc/wins}{1/5}
\pndef{e13d/cifar100-20t/uniform/separate/adaml2masked5e-4-vs-adam0/probe/ci}{[$-$6.7, $-$4.2]}
\pndef{e13d/cifar100-20t/uniform/separate/adaml2masked5e-4-vs-adam0/probe/diff}{$-$5.5}
\pndef{e13d/cifar100-20t/uniform/separate/adaml2masked5e-4-vs-adam0/probe/hw}{1.2}
\pndef{e13d/cifar100-20t/uniform/separate/adaml2masked5e-4-vs-adam0/probe/n}{5}
\pndef{e13d/cifar100-20t/uniform/separate/adaml2masked5e-4-vs-adam0/probe/p}{$<$0.001}
\pndef{e13d/cifar100-20t/uniform/separate/adaml2masked5e-4-vs-adam0/probe/wins}{0/5}
\pndef{e13d/cifar100-20t/uniform/separate/adaml2masked5e-4-vs-adaml21e-4/acc/ci}{[$-$1.8, $+$2.5]}
\pndef{e13d/cifar100-20t/uniform/separate/adaml2masked5e-4-vs-adaml21e-4/acc/diff}{$+$0.3}
\pndef{e13d/cifar100-20t/uniform/separate/adaml2masked5e-4-vs-adaml21e-4/acc/hw}{2.1}
\pndef{e13d/cifar100-20t/uniform/separate/adaml2masked5e-4-vs-adaml21e-4/acc/n}{5}
\pndef{e13d/cifar100-20t/uniform/separate/adaml2masked5e-4-vs-adaml21e-4/acc/p}{0.696}
\pndef{e13d/cifar100-20t/uniform/separate/adaml2masked5e-4-vs-adaml21e-4/acc/wins}{4/5}
\pndef{e13d/cifar100-20t/uniform/separate/adaml2masked5e-4-vs-adaml21e-4/probe/ci}{[$-$2.1, $+$0.5]}
\pndef{e13d/cifar100-20t/uniform/separate/adaml2masked5e-4-vs-adaml21e-4/probe/diff}{$-$0.8}
\pndef{e13d/cifar100-20t/uniform/separate/adaml2masked5e-4-vs-adaml21e-4/probe/hw}{1.3}
\pndef{e13d/cifar100-20t/uniform/separate/adaml2masked5e-4-vs-adaml21e-4/probe/n}{5}
\pndef{e13d/cifar100-20t/uniform/separate/adaml2masked5e-4-vs-adaml21e-4/probe/p}{0.161}
\pndef{e13d/cifar100-20t/uniform/separate/adaml2masked5e-4-vs-adaml21e-4/probe/wins}{1/5}
\pndef{e13d/cifar100-20t/uniform/separate/adaml2masked5e-4-vs-adaml25e-4/acc/ci}{[$-$1.0, $+$3.1]}
\pndef{e13d/cifar100-20t/uniform/separate/adaml2masked5e-4-vs-adaml25e-4/acc/diff}{$+$1.1}
\pndef{e13d/cifar100-20t/uniform/separate/adaml2masked5e-4-vs-adaml25e-4/acc/hw}{2.0}
\pndef{e13d/cifar100-20t/uniform/separate/adaml2masked5e-4-vs-adaml25e-4/acc/n}{5}
\pndef{e13d/cifar100-20t/uniform/separate/adaml2masked5e-4-vs-adaml25e-4/acc/p}{0.217}
\pndef{e13d/cifar100-20t/uniform/separate/adaml2masked5e-4-vs-adaml25e-4/acc/wins}{4/5}
\pndef{e13d/cifar100-20t/uniform/separate/adaml2masked5e-4-vs-adaml25e-4/probe/ci}{[$+$2.1, $+$5.0]}
\pndef{e13d/cifar100-20t/uniform/separate/adaml2masked5e-4-vs-adaml25e-4/probe/diff}{$+$3.6}
\pndef{e13d/cifar100-20t/uniform/separate/adaml2masked5e-4-vs-adaml25e-4/probe/hw}{1.4}
\pndef{e13d/cifar100-20t/uniform/separate/adaml2masked5e-4-vs-adaml25e-4/probe/n}{5}
\pndef{e13d/cifar100-20t/uniform/separate/adaml2masked5e-4-vs-adaml25e-4/probe/p}{0.002}
\pndef{e13d/cifar100-20t/uniform/separate/adaml2masked5e-4-vs-adaml25e-4/probe/wins}{5/5}
\pndef{e13d/cifar100-20t/uniform/separate/adaml2masked5e-4-vs-adamw0.05/acc/ci}{[$-$7.6, $+$3.6]}
\pndef{e13d/cifar100-20t/uniform/separate/adaml2masked5e-4-vs-adamw0.05/acc/diff}{$-$2.0}
\pndef{e13d/cifar100-20t/uniform/separate/adaml2masked5e-4-vs-adamw0.05/acc/hw}{5.6}
\pndef{e13d/cifar100-20t/uniform/separate/adaml2masked5e-4-vs-adamw0.05/acc/n}{5}
\pndef{e13d/cifar100-20t/uniform/separate/adaml2masked5e-4-vs-adamw0.05/acc/p}{0.386}
\pndef{e13d/cifar100-20t/uniform/separate/adaml2masked5e-4-vs-adamw0.05/acc/wins}{1/5}
\pndef{e13d/cifar100-20t/uniform/separate/adaml2masked5e-4-vs-adamw0.05/probe/ci}{[$-$5.5, $-$4.1]}
\pndef{e13d/cifar100-20t/uniform/separate/adaml2masked5e-4-vs-adamw0.05/probe/diff}{$-$4.8}
\pndef{e13d/cifar100-20t/uniform/separate/adaml2masked5e-4-vs-adamw0.05/probe/hw}{0.7}
\pndef{e13d/cifar100-20t/uniform/separate/adaml2masked5e-4-vs-adamw0.05/probe/n}{5}
\pndef{e13d/cifar100-20t/uniform/separate/adaml2masked5e-4-vs-adamw0.05/probe/p}{$<$0.001}
\pndef{e13d/cifar100-20t/uniform/separate/adaml2masked5e-4-vs-adamw0.05/probe/wins}{0/5}
\pndef{e13d/cifar100-20t/uniform/separate/adaml2masked5e-4-vs-sgd1e-4/acc/ci}{[$-$22.7, $-$10.9]}
\pndef{e13d/cifar100-20t/uniform/separate/adaml2masked5e-4-vs-sgd1e-4/acc/diff}{$-$16.8}
\pndef{e13d/cifar100-20t/uniform/separate/adaml2masked5e-4-vs-sgd1e-4/acc/hw}{5.9}
\pndef{e13d/cifar100-20t/uniform/separate/adaml2masked5e-4-vs-sgd1e-4/acc/n}{5}
\pndef{e13d/cifar100-20t/uniform/separate/adaml2masked5e-4-vs-sgd1e-4/acc/p}{0.001}
\pndef{e13d/cifar100-20t/uniform/separate/adaml2masked5e-4-vs-sgd1e-4/acc/wins}{0/5}
\pndef{e13d/cifar100-20t/uniform/separate/adaml2masked5e-4-vs-sgd1e-4/probe/ci}{[$-$7.7, $-$6.0]}
\pndef{e13d/cifar100-20t/uniform/separate/adaml2masked5e-4-vs-sgd1e-4/probe/diff}{$-$6.9}
\pndef{e13d/cifar100-20t/uniform/separate/adaml2masked5e-4-vs-sgd1e-4/probe/hw}{0.9}
\pndef{e13d/cifar100-20t/uniform/separate/adaml2masked5e-4-vs-sgd1e-4/probe/n}{5}
\pndef{e13d/cifar100-20t/uniform/separate/adaml2masked5e-4-vs-sgd1e-4/probe/p}{$<$0.001}
\pndef{e13d/cifar100-20t/uniform/separate/adaml2masked5e-4-vs-sgd1e-4/probe/wins}{0/5}
\pndef{e13d/cifar100-20t/uniform/separate/adamw0.05-vs-adam0/acc/ci}{[$-$6.9, $+$3.4]}
\pndef{e13d/cifar100-20t/uniform/separate/adamw0.05-vs-adam0/acc/diff}{$-$1.7}
\pndef{e13d/cifar100-20t/uniform/separate/adamw0.05-vs-adam0/acc/hw}{5.2}
\pndef{e13d/cifar100-20t/uniform/separate/adamw0.05-vs-adam0/acc/n}{5}
\pndef{e13d/cifar100-20t/uniform/separate/adamw0.05-vs-adam0/acc/p}{0.406}
\pndef{e13d/cifar100-20t/uniform/separate/adamw0.05-vs-adam0/acc/wins}{2/5}
\pndef{e13d/cifar100-20t/uniform/separate/adamw0.05-vs-adam0/probe/ci}{[$-$1.8, $+$0.5]}
\pndef{e13d/cifar100-20t/uniform/separate/adamw0.05-vs-adam0/probe/diff}{$-$0.6}
\pndef{e13d/cifar100-20t/uniform/separate/adamw0.05-vs-adam0/probe/hw}{1.1}
\pndef{e13d/cifar100-20t/uniform/separate/adamw0.05-vs-adam0/probe/n}{5}
\pndef{e13d/cifar100-20t/uniform/separate/adamw0.05-vs-adam0/probe/p}{0.177}
\pndef{e13d/cifar100-20t/uniform/separate/adamw0.05-vs-adam0/probe/wins}{1/5}
\pndef{e13d/cifar100-20t/uniform/separate/adamw0.05-vs-adaml21e-4/acc/ci}{[$-$3.0, $+$7.6]}
\pndef{e13d/cifar100-20t/uniform/separate/adamw0.05-vs-adaml21e-4/acc/diff}{$+$2.3}
\pndef{e13d/cifar100-20t/uniform/separate/adamw0.05-vs-adaml21e-4/acc/hw}{5.3}
\pndef{e13d/cifar100-20t/uniform/separate/adamw0.05-vs-adaml21e-4/acc/n}{5}
\pndef{e13d/cifar100-20t/uniform/separate/adamw0.05-vs-adaml21e-4/acc/p}{0.298}
\pndef{e13d/cifar100-20t/uniform/separate/adamw0.05-vs-adaml21e-4/acc/wins}{4/5}
\pndef{e13d/cifar100-20t/uniform/separate/adamw0.05-vs-adaml21e-4/probe/ci}{[$+$2.6, $+$5.4]}
\pndef{e13d/cifar100-20t/uniform/separate/adamw0.05-vs-adaml21e-4/probe/diff}{$+$4.0}
\pndef{e13d/cifar100-20t/uniform/separate/adamw0.05-vs-adaml21e-4/probe/hw}{1.4}
\pndef{e13d/cifar100-20t/uniform/separate/adamw0.05-vs-adaml21e-4/probe/n}{5}
\pndef{e13d/cifar100-20t/uniform/separate/adamw0.05-vs-adaml21e-4/probe/p}{0.001}
\pndef{e13d/cifar100-20t/uniform/separate/adamw0.05-vs-adaml21e-4/probe/wins}{5/5}
\pndef{e13d/cifar100-20t/uniform/separate/adamw0.05-vs-adaml25e-4/acc/ci}{[$-$2.1, $+$8.2]}
\pndef{e13d/cifar100-20t/uniform/separate/adamw0.05-vs-adaml25e-4/acc/diff}{$+$3.0}
\pndef{e13d/cifar100-20t/uniform/separate/adamw0.05-vs-adaml25e-4/acc/hw}{5.1}
\pndef{e13d/cifar100-20t/uniform/separate/adamw0.05-vs-adaml25e-4/acc/n}{5}
\pndef{e13d/cifar100-20t/uniform/separate/adamw0.05-vs-adaml25e-4/acc/p}{0.177}
\pndef{e13d/cifar100-20t/uniform/separate/adamw0.05-vs-adaml25e-4/acc/wins}{4/5}
\pndef{e13d/cifar100-20t/uniform/separate/adamw0.05-vs-adaml25e-4/probe/ci}{[$+$7.2, $+$9.5]}
\pndef{e13d/cifar100-20t/uniform/separate/adamw0.05-vs-adaml25e-4/probe/diff}{$+$8.4}
\pndef{e13d/cifar100-20t/uniform/separate/adamw0.05-vs-adaml25e-4/probe/hw}{1.1}
\pndef{e13d/cifar100-20t/uniform/separate/adamw0.05-vs-adaml25e-4/probe/n}{5}
\pndef{e13d/cifar100-20t/uniform/separate/adamw0.05-vs-adaml25e-4/probe/p}{$<$0.001}
\pndef{e13d/cifar100-20t/uniform/separate/adamw0.05-vs-adaml25e-4/probe/wins}{5/5}
\pndef{e13d/cifar100-20t/uniform/separate/adamw0.05-vs-adaml2masked5e-4/acc/ci}{[$-$3.6, $+$7.6]}
\pndef{e13d/cifar100-20t/uniform/separate/adamw0.05-vs-adaml2masked5e-4/acc/diff}{$+$2.0}
\pndef{e13d/cifar100-20t/uniform/separate/adamw0.05-vs-adaml2masked5e-4/acc/hw}{5.6}
\pndef{e13d/cifar100-20t/uniform/separate/adamw0.05-vs-adaml2masked5e-4/acc/n}{5}
\pndef{e13d/cifar100-20t/uniform/separate/adamw0.05-vs-adaml2masked5e-4/acc/p}{0.386}
\pndef{e13d/cifar100-20t/uniform/separate/adamw0.05-vs-adaml2masked5e-4/acc/wins}{4/5}
\pndef{e13d/cifar100-20t/uniform/separate/adamw0.05-vs-adaml2masked5e-4/probe/ci}{[$+$4.1, $+$5.5]}
\pndef{e13d/cifar100-20t/uniform/separate/adamw0.05-vs-adaml2masked5e-4/probe/diff}{$+$4.8}
\pndef{e13d/cifar100-20t/uniform/separate/adamw0.05-vs-adaml2masked5e-4/probe/hw}{0.7}
\pndef{e13d/cifar100-20t/uniform/separate/adamw0.05-vs-adaml2masked5e-4/probe/n}{5}
\pndef{e13d/cifar100-20t/uniform/separate/adamw0.05-vs-adaml2masked5e-4/probe/p}{$<$0.001}
\pndef{e13d/cifar100-20t/uniform/separate/adamw0.05-vs-adaml2masked5e-4/probe/wins}{5/5}
\pndef{e13d/cifar100-20t/uniform/separate/adamw0.05-vs-sgd1e-4/acc/ci}{[$-$23.4, $-$6.3]}
\pndef{e13d/cifar100-20t/uniform/separate/adamw0.05-vs-sgd1e-4/acc/diff}{$-$14.9}
\pndef{e13d/cifar100-20t/uniform/separate/adamw0.05-vs-sgd1e-4/acc/hw}{8.6}
\pndef{e13d/cifar100-20t/uniform/separate/adamw0.05-vs-sgd1e-4/acc/n}{5}
\pndef{e13d/cifar100-20t/uniform/separate/adamw0.05-vs-sgd1e-4/acc/p}{0.009}
\pndef{e13d/cifar100-20t/uniform/separate/adamw0.05-vs-sgd1e-4/acc/wins}{0/5}
\pndef{e13d/cifar100-20t/uniform/separate/adamw0.05-vs-sgd1e-4/probe/ci}{[$-$3.5, $-$0.6]}
\pndef{e13d/cifar100-20t/uniform/separate/adamw0.05-vs-sgd1e-4/probe/diff}{$-$2.1}
\pndef{e13d/cifar100-20t/uniform/separate/adamw0.05-vs-sgd1e-4/probe/hw}{1.4}
\pndef{e13d/cifar100-20t/uniform/separate/adamw0.05-vs-sgd1e-4/probe/n}{5}
\pndef{e13d/cifar100-20t/uniform/separate/adamw0.05-vs-sgd1e-4/probe/p}{0.017}
\pndef{e13d/cifar100-20t/uniform/separate/adamw0.05-vs-sgd1e-4/probe/wins}{0/5}
\pndef{e13d/cifar100-20t/uniform/shared/adaml21e-4-vs-adam0/acc/ci}{[$-$10.2, $-$0.1]}
\pndef{e13d/cifar100-20t/uniform/shared/adaml21e-4-vs-adam0/acc/diff}{$-$5.2}
\pndef{e13d/cifar100-20t/uniform/shared/adaml21e-4-vs-adam0/acc/hw}{5.0}
\pndef{e13d/cifar100-20t/uniform/shared/adaml21e-4-vs-adam0/acc/n}{5}
\pndef{e13d/cifar100-20t/uniform/shared/adaml21e-4-vs-adam0/acc/p}{0.047}
\pndef{e13d/cifar100-20t/uniform/shared/adaml21e-4-vs-adam0/acc/wins}{1/5}
\pndef{e13d/cifar100-20t/uniform/shared/adaml21e-4-vs-adam0/probe/ci}{[$-$12.0, $-$10.4]}
\pndef{e13d/cifar100-20t/uniform/shared/adaml21e-4-vs-adam0/probe/diff}{$-$11.2}
\pndef{e13d/cifar100-20t/uniform/shared/adaml21e-4-vs-adam0/probe/hw}{0.8}
\pndef{e13d/cifar100-20t/uniform/shared/adaml21e-4-vs-adam0/probe/n}{5}
\pndef{e13d/cifar100-20t/uniform/shared/adaml21e-4-vs-adam0/probe/p}{$<$0.001}
\pndef{e13d/cifar100-20t/uniform/shared/adaml21e-4-vs-adam0/probe/wins}{0/5}
\pndef{e13d/cifar100-20t/uniform/shared/adaml21e-4-vs-adaml25e-4/acc/ci}{[$-$2.3, $+$1.2]}
\pndef{e13d/cifar100-20t/uniform/shared/adaml21e-4-vs-adaml25e-4/acc/diff}{$-$0.5}
\pndef{e13d/cifar100-20t/uniform/shared/adaml21e-4-vs-adaml25e-4/acc/hw}{1.7}
\pndef{e13d/cifar100-20t/uniform/shared/adaml21e-4-vs-adaml25e-4/acc/n}{5}
\pndef{e13d/cifar100-20t/uniform/shared/adaml21e-4-vs-adaml25e-4/acc/p}{0.423}
\pndef{e13d/cifar100-20t/uniform/shared/adaml21e-4-vs-adaml25e-4/acc/wins}{3/5}
\pndef{e13d/cifar100-20t/uniform/shared/adaml21e-4-vs-adaml25e-4/probe/ci}{[$+$5.1, $+$7.5]}
\pndef{e13d/cifar100-20t/uniform/shared/adaml21e-4-vs-adaml25e-4/probe/diff}{$+$6.3}
\pndef{e13d/cifar100-20t/uniform/shared/adaml21e-4-vs-adaml25e-4/probe/hw}{1.2}
\pndef{e13d/cifar100-20t/uniform/shared/adaml21e-4-vs-adaml25e-4/probe/n}{5}
\pndef{e13d/cifar100-20t/uniform/shared/adaml21e-4-vs-adaml25e-4/probe/p}{$<$0.001}
\pndef{e13d/cifar100-20t/uniform/shared/adaml21e-4-vs-adaml25e-4/probe/wins}{5/5}
\pndef{e13d/cifar100-20t/uniform/shared/adaml21e-4-vs-adaml2masked5e-4/acc/ci}{[$-$7.3, $-$3.4]}
\pndef{e13d/cifar100-20t/uniform/shared/adaml21e-4-vs-adaml2masked5e-4/acc/diff}{$-$5.3}
\pndef{e13d/cifar100-20t/uniform/shared/adaml21e-4-vs-adaml2masked5e-4/acc/hw}{1.9}
\pndef{e13d/cifar100-20t/uniform/shared/adaml21e-4-vs-adaml2masked5e-4/acc/n}{5}
\pndef{e13d/cifar100-20t/uniform/shared/adaml21e-4-vs-adaml2masked5e-4/acc/p}{0.002}
\pndef{e13d/cifar100-20t/uniform/shared/adaml21e-4-vs-adaml2masked5e-4/acc/wins}{0/5}
\pndef{e13d/cifar100-20t/uniform/shared/adaml21e-4-vs-adaml2masked5e-4/probe/ci}{[$-$8.1, $-$5.5]}
\pndef{e13d/cifar100-20t/uniform/shared/adaml21e-4-vs-adaml2masked5e-4/probe/diff}{$-$6.8}
\pndef{e13d/cifar100-20t/uniform/shared/adaml21e-4-vs-adaml2masked5e-4/probe/hw}{1.3}
\pndef{e13d/cifar100-20t/uniform/shared/adaml21e-4-vs-adaml2masked5e-4/probe/n}{5}
\pndef{e13d/cifar100-20t/uniform/shared/adaml21e-4-vs-adaml2masked5e-4/probe/p}{$<$0.001}
\pndef{e13d/cifar100-20t/uniform/shared/adaml21e-4-vs-adaml2masked5e-4/probe/wins}{0/5}
\pndef{e13d/cifar100-20t/uniform/shared/adaml21e-4-vs-adamw0.05/acc/ci}{[$-$11.8, $-$0.5]}
\pndef{e13d/cifar100-20t/uniform/shared/adaml21e-4-vs-adamw0.05/acc/diff}{$-$6.1}
\pndef{e13d/cifar100-20t/uniform/shared/adaml21e-4-vs-adamw0.05/acc/hw}{5.7}
\pndef{e13d/cifar100-20t/uniform/shared/adaml21e-4-vs-adamw0.05/acc/n}{5}
\pndef{e13d/cifar100-20t/uniform/shared/adaml21e-4-vs-adamw0.05/acc/p}{0.040}
\pndef{e13d/cifar100-20t/uniform/shared/adaml21e-4-vs-adamw0.05/acc/wins}{1/5}
\pndef{e13d/cifar100-20t/uniform/shared/adaml21e-4-vs-adamw0.05/probe/ci}{[$-$12.7, $-$9.7]}
\pndef{e13d/cifar100-20t/uniform/shared/adaml21e-4-vs-adamw0.05/probe/diff}{$-$11.2}
\pndef{e13d/cifar100-20t/uniform/shared/adaml21e-4-vs-adamw0.05/probe/hw}{1.5}
\pndef{e13d/cifar100-20t/uniform/shared/adaml21e-4-vs-adamw0.05/probe/n}{5}
\pndef{e13d/cifar100-20t/uniform/shared/adaml21e-4-vs-adamw0.05/probe/p}{$<$0.001}
\pndef{e13d/cifar100-20t/uniform/shared/adaml21e-4-vs-adamw0.05/probe/wins}{0/5}
\pndef{e13d/cifar100-20t/uniform/shared/adaml21e-4-vs-sgd1e-4/acc/ci}{[$-$25.6, $-$19.2]}
\pndef{e13d/cifar100-20t/uniform/shared/adaml21e-4-vs-sgd1e-4/acc/diff}{$-$22.4}
\pndef{e13d/cifar100-20t/uniform/shared/adaml21e-4-vs-sgd1e-4/acc/hw}{3.2}
\pndef{e13d/cifar100-20t/uniform/shared/adaml21e-4-vs-sgd1e-4/acc/n}{5}
\pndef{e13d/cifar100-20t/uniform/shared/adaml21e-4-vs-sgd1e-4/acc/p}{$<$0.001}
\pndef{e13d/cifar100-20t/uniform/shared/adaml21e-4-vs-sgd1e-4/acc/wins}{0/5}
\pndef{e13d/cifar100-20t/uniform/shared/adaml21e-4-vs-sgd1e-4/probe/ci}{[$-$13.8, $-$13.2]}
\pndef{e13d/cifar100-20t/uniform/shared/adaml21e-4-vs-sgd1e-4/probe/diff}{$-$13.5}
\pndef{e13d/cifar100-20t/uniform/shared/adaml21e-4-vs-sgd1e-4/probe/hw}{0.3}
\pndef{e13d/cifar100-20t/uniform/shared/adaml21e-4-vs-sgd1e-4/probe/n}{5}
\pndef{e13d/cifar100-20t/uniform/shared/adaml21e-4-vs-sgd1e-4/probe/p}{$<$0.001}
\pndef{e13d/cifar100-20t/uniform/shared/adaml21e-4-vs-sgd1e-4/probe/wins}{0/5}
\pndef{e13d/cifar100-20t/uniform/shared/adaml25e-4-vs-adam0/acc/ci}{[$-$9.0, $-$0.3]}
\pndef{e13d/cifar100-20t/uniform/shared/adaml25e-4-vs-adam0/acc/diff}{$-$4.6}
\pndef{e13d/cifar100-20t/uniform/shared/adaml25e-4-vs-adam0/acc/hw}{4.4}
\pndef{e13d/cifar100-20t/uniform/shared/adaml25e-4-vs-adam0/acc/n}{5}
\pndef{e13d/cifar100-20t/uniform/shared/adaml25e-4-vs-adam0/acc/p}{0.042}
\pndef{e13d/cifar100-20t/uniform/shared/adaml25e-4-vs-adam0/acc/wins}{1/5}
\pndef{e13d/cifar100-20t/uniform/shared/adaml25e-4-vs-adam0/probe/ci}{[$-$19.1, $-$15.8]}
\pndef{e13d/cifar100-20t/uniform/shared/adaml25e-4-vs-adam0/probe/diff}{$-$17.4}
\pndef{e13d/cifar100-20t/uniform/shared/adaml25e-4-vs-adam0/probe/hw}{1.7}
\pndef{e13d/cifar100-20t/uniform/shared/adaml25e-4-vs-adam0/probe/n}{5}
\pndef{e13d/cifar100-20t/uniform/shared/adaml25e-4-vs-adam0/probe/p}{$<$0.001}
\pndef{e13d/cifar100-20t/uniform/shared/adaml25e-4-vs-adam0/probe/wins}{0/5}
\pndef{e13d/cifar100-20t/uniform/shared/adaml25e-4-vs-adaml21e-4/acc/ci}{[$-$1.2, $+$2.3]}
\pndef{e13d/cifar100-20t/uniform/shared/adaml25e-4-vs-adaml21e-4/acc/diff}{$+$0.5}
\pndef{e13d/cifar100-20t/uniform/shared/adaml25e-4-vs-adaml21e-4/acc/hw}{1.7}
\pndef{e13d/cifar100-20t/uniform/shared/adaml25e-4-vs-adaml21e-4/acc/n}{5}
\pndef{e13d/cifar100-20t/uniform/shared/adaml25e-4-vs-adaml21e-4/acc/p}{0.423}
\pndef{e13d/cifar100-20t/uniform/shared/adaml25e-4-vs-adaml21e-4/acc/wins}{2/5}
\pndef{e13d/cifar100-20t/uniform/shared/adaml25e-4-vs-adaml21e-4/probe/ci}{[$-$7.5, $-$5.1]}
\pndef{e13d/cifar100-20t/uniform/shared/adaml25e-4-vs-adaml21e-4/probe/diff}{$-$6.3}
\pndef{e13d/cifar100-20t/uniform/shared/adaml25e-4-vs-adaml21e-4/probe/hw}{1.2}
\pndef{e13d/cifar100-20t/uniform/shared/adaml25e-4-vs-adaml21e-4/probe/n}{5}
\pndef{e13d/cifar100-20t/uniform/shared/adaml25e-4-vs-adaml21e-4/probe/p}{$<$0.001}
\pndef{e13d/cifar100-20t/uniform/shared/adaml25e-4-vs-adaml21e-4/probe/wins}{0/5}
\pndef{e13d/cifar100-20t/uniform/shared/adaml25e-4-vs-adaml2masked5e-4/acc/ci}{[$-$7.6, $-$2.0]}
\pndef{e13d/cifar100-20t/uniform/shared/adaml25e-4-vs-adaml2masked5e-4/acc/diff}{$-$4.8}
\pndef{e13d/cifar100-20t/uniform/shared/adaml25e-4-vs-adaml2masked5e-4/acc/hw}{2.8}
\pndef{e13d/cifar100-20t/uniform/shared/adaml25e-4-vs-adaml2masked5e-4/acc/n}{5}
\pndef{e13d/cifar100-20t/uniform/shared/adaml25e-4-vs-adaml2masked5e-4/acc/p}{0.009}
\pndef{e13d/cifar100-20t/uniform/shared/adaml25e-4-vs-adaml2masked5e-4/acc/wins}{0/5}
\pndef{e13d/cifar100-20t/uniform/shared/adaml25e-4-vs-adaml2masked5e-4/probe/ci}{[$-$15.4, $-$10.7]}
\pndef{e13d/cifar100-20t/uniform/shared/adaml25e-4-vs-adaml2masked5e-4/probe/diff}{$-$13.1}
\pndef{e13d/cifar100-20t/uniform/shared/adaml25e-4-vs-adaml2masked5e-4/probe/hw}{2.3}
\pndef{e13d/cifar100-20t/uniform/shared/adaml25e-4-vs-adaml2masked5e-4/probe/n}{5}
\pndef{e13d/cifar100-20t/uniform/shared/adaml25e-4-vs-adaml2masked5e-4/probe/p}{$<$0.001}
\pndef{e13d/cifar100-20t/uniform/shared/adaml25e-4-vs-adaml2masked5e-4/probe/wins}{0/5}
\pndef{e13d/cifar100-20t/uniform/shared/adaml25e-4-vs-adamw0.05/acc/ci}{[$-$10.3, $-$0.9]}
\pndef{e13d/cifar100-20t/uniform/shared/adaml25e-4-vs-adamw0.05/acc/diff}{$-$5.6}
\pndef{e13d/cifar100-20t/uniform/shared/adaml25e-4-vs-adamw0.05/acc/hw}{4.7}
\pndef{e13d/cifar100-20t/uniform/shared/adaml25e-4-vs-adamw0.05/acc/n}{5}
\pndef{e13d/cifar100-20t/uniform/shared/adaml25e-4-vs-adamw0.05/acc/p}{0.030}
\pndef{e13d/cifar100-20t/uniform/shared/adaml25e-4-vs-adamw0.05/acc/wins}{1/5}
\pndef{e13d/cifar100-20t/uniform/shared/adaml25e-4-vs-adamw0.05/probe/ci}{[$-$18.9, $-$16.0]}
\pndef{e13d/cifar100-20t/uniform/shared/adaml25e-4-vs-adamw0.05/probe/diff}{$-$17.5}
\pndef{e13d/cifar100-20t/uniform/shared/adaml25e-4-vs-adamw0.05/probe/hw}{1.4}
\pndef{e13d/cifar100-20t/uniform/shared/adaml25e-4-vs-adamw0.05/probe/n}{5}
\pndef{e13d/cifar100-20t/uniform/shared/adaml25e-4-vs-adamw0.05/probe/p}{$<$0.001}
\pndef{e13d/cifar100-20t/uniform/shared/adaml25e-4-vs-adamw0.05/probe/wins}{0/5}
\pndef{e13d/cifar100-20t/uniform/shared/adaml25e-4-vs-sgd1e-4/acc/ci}{[$-$25.3, $-$18.3]}
\pndef{e13d/cifar100-20t/uniform/shared/adaml25e-4-vs-sgd1e-4/acc/diff}{$-$21.8}
\pndef{e13d/cifar100-20t/uniform/shared/adaml25e-4-vs-sgd1e-4/acc/hw}{3.5}
\pndef{e13d/cifar100-20t/uniform/shared/adaml25e-4-vs-sgd1e-4/acc/n}{5}
\pndef{e13d/cifar100-20t/uniform/shared/adaml25e-4-vs-sgd1e-4/acc/p}{$<$0.001}
\pndef{e13d/cifar100-20t/uniform/shared/adaml25e-4-vs-sgd1e-4/acc/wins}{0/5}
\pndef{e13d/cifar100-20t/uniform/shared/adaml25e-4-vs-sgd1e-4/probe/ci}{[$-$21.2, $-$18.4]}
\pndef{e13d/cifar100-20t/uniform/shared/adaml25e-4-vs-sgd1e-4/probe/diff}{$-$19.8}
\pndef{e13d/cifar100-20t/uniform/shared/adaml25e-4-vs-sgd1e-4/probe/hw}{1.4}
\pndef{e13d/cifar100-20t/uniform/shared/adaml25e-4-vs-sgd1e-4/probe/n}{5}
\pndef{e13d/cifar100-20t/uniform/shared/adaml25e-4-vs-sgd1e-4/probe/p}{$<$0.001}
\pndef{e13d/cifar100-20t/uniform/shared/adaml25e-4-vs-sgd1e-4/probe/wins}{0/5}
\pndef{e13d/cifar100-20t/uniform/shared/adaml2masked5e-4-vs-adam0/acc/ci}{[$-$4.0, $+$4.4]}
\pndef{e13d/cifar100-20t/uniform/shared/adaml2masked5e-4-vs-adam0/acc/diff}{$+$0.2}
\pndef{e13d/cifar100-20t/uniform/shared/adaml2masked5e-4-vs-adam0/acc/hw}{4.2}
\pndef{e13d/cifar100-20t/uniform/shared/adaml2masked5e-4-vs-adam0/acc/n}{5}
\pndef{e13d/cifar100-20t/uniform/shared/adaml2masked5e-4-vs-adam0/acc/p}{0.908}
\pndef{e13d/cifar100-20t/uniform/shared/adaml2masked5e-4-vs-adam0/acc/wins}{1/5}
\pndef{e13d/cifar100-20t/uniform/shared/adaml2masked5e-4-vs-adam0/probe/ci}{[$-$5.9, $-$2.9]}
\pndef{e13d/cifar100-20t/uniform/shared/adaml2masked5e-4-vs-adam0/probe/diff}{$-$4.4}
\pndef{e13d/cifar100-20t/uniform/shared/adaml2masked5e-4-vs-adam0/probe/hw}{1.5}
\pndef{e13d/cifar100-20t/uniform/shared/adaml2masked5e-4-vs-adam0/probe/n}{5}
\pndef{e13d/cifar100-20t/uniform/shared/adaml2masked5e-4-vs-adam0/probe/p}{0.001}
\pndef{e13d/cifar100-20t/uniform/shared/adaml2masked5e-4-vs-adam0/probe/wins}{0/5}
\pndef{e13d/cifar100-20t/uniform/shared/adaml2masked5e-4-vs-adaml21e-4/acc/ci}{[$+$3.4, $+$7.3]}
\pndef{e13d/cifar100-20t/uniform/shared/adaml2masked5e-4-vs-adaml21e-4/acc/diff}{$+$5.3}
\pndef{e13d/cifar100-20t/uniform/shared/adaml2masked5e-4-vs-adaml21e-4/acc/hw}{1.9}
\pndef{e13d/cifar100-20t/uniform/shared/adaml2masked5e-4-vs-adaml21e-4/acc/n}{5}
\pndef{e13d/cifar100-20t/uniform/shared/adaml2masked5e-4-vs-adaml21e-4/acc/p}{0.002}
\pndef{e13d/cifar100-20t/uniform/shared/adaml2masked5e-4-vs-adaml21e-4/acc/wins}{5/5}
\pndef{e13d/cifar100-20t/uniform/shared/adaml2masked5e-4-vs-adaml21e-4/probe/ci}{[$+$5.5, $+$8.1]}
\pndef{e13d/cifar100-20t/uniform/shared/adaml2masked5e-4-vs-adaml21e-4/probe/diff}{$+$6.8}
\pndef{e13d/cifar100-20t/uniform/shared/adaml2masked5e-4-vs-adaml21e-4/probe/hw}{1.3}
\pndef{e13d/cifar100-20t/uniform/shared/adaml2masked5e-4-vs-adaml21e-4/probe/n}{5}
\pndef{e13d/cifar100-20t/uniform/shared/adaml2masked5e-4-vs-adaml21e-4/probe/p}{$<$0.001}
\pndef{e13d/cifar100-20t/uniform/shared/adaml2masked5e-4-vs-adaml21e-4/probe/wins}{5/5}
\pndef{e13d/cifar100-20t/uniform/shared/adaml2masked5e-4-vs-adaml25e-4/acc/ci}{[$+$2.0, $+$7.6]}
\pndef{e13d/cifar100-20t/uniform/shared/adaml2masked5e-4-vs-adaml25e-4/acc/diff}{$+$4.8}
\pndef{e13d/cifar100-20t/uniform/shared/adaml2masked5e-4-vs-adaml25e-4/acc/hw}{2.8}
\pndef{e13d/cifar100-20t/uniform/shared/adaml2masked5e-4-vs-adaml25e-4/acc/n}{5}
\pndef{e13d/cifar100-20t/uniform/shared/adaml2masked5e-4-vs-adaml25e-4/acc/p}{0.009}
\pndef{e13d/cifar100-20t/uniform/shared/adaml2masked5e-4-vs-adaml25e-4/acc/wins}{5/5}
\pndef{e13d/cifar100-20t/uniform/shared/adaml2masked5e-4-vs-adaml25e-4/probe/ci}{[$+$10.7, $+$15.4]}
\pndef{e13d/cifar100-20t/uniform/shared/adaml2masked5e-4-vs-adaml25e-4/probe/diff}{$+$13.1}
\pndef{e13d/cifar100-20t/uniform/shared/adaml2masked5e-4-vs-adaml25e-4/probe/hw}{2.3}
\pndef{e13d/cifar100-20t/uniform/shared/adaml2masked5e-4-vs-adaml25e-4/probe/n}{5}
\pndef{e13d/cifar100-20t/uniform/shared/adaml2masked5e-4-vs-adaml25e-4/probe/p}{$<$0.001}
\pndef{e13d/cifar100-20t/uniform/shared/adaml2masked5e-4-vs-adaml25e-4/probe/wins}{5/5}
\pndef{e13d/cifar100-20t/uniform/shared/adaml2masked5e-4-vs-adamw0.05/acc/ci}{[$-$5.7, $+$4.1]}
\pndef{e13d/cifar100-20t/uniform/shared/adaml2masked5e-4-vs-adamw0.05/acc/diff}{$-$0.8}
\pndef{e13d/cifar100-20t/uniform/shared/adaml2masked5e-4-vs-adamw0.05/acc/hw}{4.9}
\pndef{e13d/cifar100-20t/uniform/shared/adaml2masked5e-4-vs-adamw0.05/acc/n}{5}
\pndef{e13d/cifar100-20t/uniform/shared/adaml2masked5e-4-vs-adamw0.05/acc/p}{0.673}
\pndef{e13d/cifar100-20t/uniform/shared/adaml2masked5e-4-vs-adamw0.05/acc/wins}{1/5}
\pndef{e13d/cifar100-20t/uniform/shared/adaml2masked5e-4-vs-adamw0.05/probe/ci}{[$-$6.4, $-$2.5]}
\pndef{e13d/cifar100-20t/uniform/shared/adaml2masked5e-4-vs-adamw0.05/probe/diff}{$-$4.4}
\pndef{e13d/cifar100-20t/uniform/shared/adaml2masked5e-4-vs-adamw0.05/probe/hw}{1.9}
\pndef{e13d/cifar100-20t/uniform/shared/adaml2masked5e-4-vs-adamw0.05/probe/n}{5}
\pndef{e13d/cifar100-20t/uniform/shared/adaml2masked5e-4-vs-adamw0.05/probe/p}{0.003}
\pndef{e13d/cifar100-20t/uniform/shared/adaml2masked5e-4-vs-adamw0.05/probe/wins}{0/5}
\pndef{e13d/cifar100-20t/uniform/shared/adaml2masked5e-4-vs-sgd1e-4/acc/ci}{[$-$20.6, $-$13.5]}
\pndef{e13d/cifar100-20t/uniform/shared/adaml2masked5e-4-vs-sgd1e-4/acc/diff}{$-$17.0}
\pndef{e13d/cifar100-20t/uniform/shared/adaml2masked5e-4-vs-sgd1e-4/acc/hw}{3.6}
\pndef{e13d/cifar100-20t/uniform/shared/adaml2masked5e-4-vs-sgd1e-4/acc/n}{5}
\pndef{e13d/cifar100-20t/uniform/shared/adaml2masked5e-4-vs-sgd1e-4/acc/p}{$<$0.001}
\pndef{e13d/cifar100-20t/uniform/shared/adaml2masked5e-4-vs-sgd1e-4/acc/wins}{0/5}
\pndef{e13d/cifar100-20t/uniform/shared/adaml2masked5e-4-vs-sgd1e-4/probe/ci}{[$-$7.8, $-$5.6]}
\pndef{e13d/cifar100-20t/uniform/shared/adaml2masked5e-4-vs-sgd1e-4/probe/diff}{$-$6.7}
\pndef{e13d/cifar100-20t/uniform/shared/adaml2masked5e-4-vs-sgd1e-4/probe/hw}{1.1}
\pndef{e13d/cifar100-20t/uniform/shared/adaml2masked5e-4-vs-sgd1e-4/probe/n}{5}
\pndef{e13d/cifar100-20t/uniform/shared/adaml2masked5e-4-vs-sgd1e-4/probe/p}{$<$0.001}
\pndef{e13d/cifar100-20t/uniform/shared/adaml2masked5e-4-vs-sgd1e-4/probe/wins}{0/5}
\pndef{e13d/cifar100-20t/uniform/shared/adamw0.05-vs-adam0/acc/ci}{[$-$0.5, $+$2.5]}
\pndef{e13d/cifar100-20t/uniform/shared/adamw0.05-vs-adam0/acc/diff}{$+$1.0}
\pndef{e13d/cifar100-20t/uniform/shared/adamw0.05-vs-adam0/acc/hw}{1.5}
\pndef{e13d/cifar100-20t/uniform/shared/adamw0.05-vs-adam0/acc/n}{5}
\pndef{e13d/cifar100-20t/uniform/shared/adamw0.05-vs-adam0/acc/p}{0.141}
\pndef{e13d/cifar100-20t/uniform/shared/adamw0.05-vs-adam0/acc/wins}{5/5}
\pndef{e13d/cifar100-20t/uniform/shared/adamw0.05-vs-adam0/probe/ci}{[$-$1.4, $+$1.4]}
\pndef{e13d/cifar100-20t/uniform/shared/adamw0.05-vs-adam0/probe/diff}{0.0}
\pndef{e13d/cifar100-20t/uniform/shared/adamw0.05-vs-adam0/probe/hw}{1.4}
\pndef{e13d/cifar100-20t/uniform/shared/adamw0.05-vs-adam0/probe/n}{5}
\pndef{e13d/cifar100-20t/uniform/shared/adamw0.05-vs-adam0/probe/p}{0.976}
\pndef{e13d/cifar100-20t/uniform/shared/adamw0.05-vs-adam0/probe/wins}{1/5}
\pndef{e13d/cifar100-20t/uniform/shared/adamw0.05-vs-adaml21e-4/acc/ci}{[$+$0.5, $+$11.8]}
\pndef{e13d/cifar100-20t/uniform/shared/adamw0.05-vs-adaml21e-4/acc/diff}{$+$6.1}
\pndef{e13d/cifar100-20t/uniform/shared/adamw0.05-vs-adaml21e-4/acc/hw}{5.7}
\pndef{e13d/cifar100-20t/uniform/shared/adamw0.05-vs-adaml21e-4/acc/n}{5}
\pndef{e13d/cifar100-20t/uniform/shared/adamw0.05-vs-adaml21e-4/acc/p}{0.040}
\pndef{e13d/cifar100-20t/uniform/shared/adamw0.05-vs-adaml21e-4/acc/wins}{4/5}
\pndef{e13d/cifar100-20t/uniform/shared/adamw0.05-vs-adaml21e-4/probe/ci}{[$+$9.7, $+$12.7]}
\pndef{e13d/cifar100-20t/uniform/shared/adamw0.05-vs-adaml21e-4/probe/diff}{$+$11.2}
\pndef{e13d/cifar100-20t/uniform/shared/adamw0.05-vs-adaml21e-4/probe/hw}{1.5}
\pndef{e13d/cifar100-20t/uniform/shared/adamw0.05-vs-adaml21e-4/probe/n}{5}
\pndef{e13d/cifar100-20t/uniform/shared/adamw0.05-vs-adaml21e-4/probe/p}{$<$0.001}
\pndef{e13d/cifar100-20t/uniform/shared/adamw0.05-vs-adaml21e-4/probe/wins}{5/5}
\pndef{e13d/cifar100-20t/uniform/shared/adamw0.05-vs-adaml25e-4/acc/ci}{[$+$0.9, $+$10.3]}
\pndef{e13d/cifar100-20t/uniform/shared/adamw0.05-vs-adaml25e-4/acc/diff}{$+$5.6}
\pndef{e13d/cifar100-20t/uniform/shared/adamw0.05-vs-adaml25e-4/acc/hw}{4.7}
\pndef{e13d/cifar100-20t/uniform/shared/adamw0.05-vs-adaml25e-4/acc/n}{5}
\pndef{e13d/cifar100-20t/uniform/shared/adamw0.05-vs-adaml25e-4/acc/p}{0.030}
\pndef{e13d/cifar100-20t/uniform/shared/adamw0.05-vs-adaml25e-4/acc/wins}{4/5}
\pndef{e13d/cifar100-20t/uniform/shared/adamw0.05-vs-adaml25e-4/probe/ci}{[$+$16.0, $+$18.9]}
\pndef{e13d/cifar100-20t/uniform/shared/adamw0.05-vs-adaml25e-4/probe/diff}{$+$17.5}
\pndef{e13d/cifar100-20t/uniform/shared/adamw0.05-vs-adaml25e-4/probe/hw}{1.4}
\pndef{e13d/cifar100-20t/uniform/shared/adamw0.05-vs-adaml25e-4/probe/n}{5}
\pndef{e13d/cifar100-20t/uniform/shared/adamw0.05-vs-adaml25e-4/probe/p}{$<$0.001}
\pndef{e13d/cifar100-20t/uniform/shared/adamw0.05-vs-adaml25e-4/probe/wins}{5/5}
\pndef{e13d/cifar100-20t/uniform/shared/adamw0.05-vs-adaml2masked5e-4/acc/ci}{[$-$4.1, $+$5.7]}
\pndef{e13d/cifar100-20t/uniform/shared/adamw0.05-vs-adaml2masked5e-4/acc/diff}{$+$0.8}
\pndef{e13d/cifar100-20t/uniform/shared/adamw0.05-vs-adaml2masked5e-4/acc/hw}{4.9}
\pndef{e13d/cifar100-20t/uniform/shared/adamw0.05-vs-adaml2masked5e-4/acc/n}{5}
\pndef{e13d/cifar100-20t/uniform/shared/adamw0.05-vs-adaml2masked5e-4/acc/p}{0.673}
\pndef{e13d/cifar100-20t/uniform/shared/adamw0.05-vs-adaml2masked5e-4/acc/wins}{4/5}
\pndef{e13d/cifar100-20t/uniform/shared/adamw0.05-vs-adaml2masked5e-4/probe/ci}{[$+$2.5, $+$6.4]}
\pndef{e13d/cifar100-20t/uniform/shared/adamw0.05-vs-adaml2masked5e-4/probe/diff}{$+$4.4}
\pndef{e13d/cifar100-20t/uniform/shared/adamw0.05-vs-adaml2masked5e-4/probe/hw}{1.9}
\pndef{e13d/cifar100-20t/uniform/shared/adamw0.05-vs-adaml2masked5e-4/probe/n}{5}
\pndef{e13d/cifar100-20t/uniform/shared/adamw0.05-vs-adaml2masked5e-4/probe/p}{0.003}
\pndef{e13d/cifar100-20t/uniform/shared/adamw0.05-vs-adaml2masked5e-4/probe/wins}{5/5}
\pndef{e13d/cifar100-20t/uniform/shared/adamw0.05-vs-sgd1e-4/acc/ci}{[$-$23.0, $-$9.5]}
\pndef{e13d/cifar100-20t/uniform/shared/adamw0.05-vs-sgd1e-4/acc/diff}{$-$16.3}
\pndef{e13d/cifar100-20t/uniform/shared/adamw0.05-vs-sgd1e-4/acc/hw}{6.8}
\pndef{e13d/cifar100-20t/uniform/shared/adamw0.05-vs-sgd1e-4/acc/n}{5}
\pndef{e13d/cifar100-20t/uniform/shared/adamw0.05-vs-sgd1e-4/acc/p}{0.003}
\pndef{e13d/cifar100-20t/uniform/shared/adamw0.05-vs-sgd1e-4/acc/wins}{0/5}
\pndef{e13d/cifar100-20t/uniform/shared/adamw0.05-vs-sgd1e-4/probe/ci}{[$-$3.8, $-$0.9]}
\pndef{e13d/cifar100-20t/uniform/shared/adamw0.05-vs-sgd1e-4/probe/diff}{$-$2.3}
\pndef{e13d/cifar100-20t/uniform/shared/adamw0.05-vs-sgd1e-4/probe/hw}{1.5}
\pndef{e13d/cifar100-20t/uniform/shared/adamw0.05-vs-sgd1e-4/probe/n}{5}
\pndef{e13d/cifar100-20t/uniform/shared/adamw0.05-vs-sgd1e-4/probe/p}{0.011}
\pndef{e13d/cifar100-20t/uniform/shared/adamw0.05-vs-sgd1e-4/probe/wins}{0/5}
\pndef{e13d/cifar100-20t/uniform/shared_reinit/adaml21e-4-vs-adam0/acc/ci}{[$-$10.0, $-$1.2]}
\pndef{e13d/cifar100-20t/uniform/shared_reinit/adaml21e-4-vs-adam0/acc/diff}{$-$5.6}
\pndef{e13d/cifar100-20t/uniform/shared_reinit/adaml21e-4-vs-adam0/acc/hw}{4.4}
\pndef{e13d/cifar100-20t/uniform/shared_reinit/adaml21e-4-vs-adam0/acc/n}{5}
\pndef{e13d/cifar100-20t/uniform/shared_reinit/adaml21e-4-vs-adam0/acc/p}{0.024}
\pndef{e13d/cifar100-20t/uniform/shared_reinit/adaml21e-4-vs-adam0/acc/wins}{0/5}
\pndef{e13d/cifar100-20t/uniform/shared_reinit/adaml21e-4-vs-adam0/probe/ci}{[$-$4.2, $-$1.9]}
\pndef{e13d/cifar100-20t/uniform/shared_reinit/adaml21e-4-vs-adam0/probe/diff}{$-$3.1}
\pndef{e13d/cifar100-20t/uniform/shared_reinit/adaml21e-4-vs-adam0/probe/hw}{1.2}
\pndef{e13d/cifar100-20t/uniform/shared_reinit/adaml21e-4-vs-adam0/probe/n}{5}
\pndef{e13d/cifar100-20t/uniform/shared_reinit/adaml21e-4-vs-adam0/probe/p}{0.002}
\pndef{e13d/cifar100-20t/uniform/shared_reinit/adaml21e-4-vs-adam0/probe/wins}{0/5}
\pndef{e13d/cifar100-20t/uniform/shared_reinit/adaml21e-4-vs-adaml25e-4/acc/ci}{[$-$3.1, $+$2.1]}
\pndef{e13d/cifar100-20t/uniform/shared_reinit/adaml21e-4-vs-adaml25e-4/acc/diff}{$-$0.5}
\pndef{e13d/cifar100-20t/uniform/shared_reinit/adaml21e-4-vs-adaml25e-4/acc/hw}{2.6}
\pndef{e13d/cifar100-20t/uniform/shared_reinit/adaml21e-4-vs-adaml25e-4/acc/n}{5}
\pndef{e13d/cifar100-20t/uniform/shared_reinit/adaml21e-4-vs-adaml25e-4/acc/p}{0.619}
\pndef{e13d/cifar100-20t/uniform/shared_reinit/adaml21e-4-vs-adaml25e-4/acc/wins}{3/5}
\pndef{e13d/cifar100-20t/uniform/shared_reinit/adaml21e-4-vs-adaml25e-4/probe/ci}{[$+$4.2, $+$6.7]}
\pndef{e13d/cifar100-20t/uniform/shared_reinit/adaml21e-4-vs-adaml25e-4/probe/diff}{$+$5.5}
\pndef{e13d/cifar100-20t/uniform/shared_reinit/adaml21e-4-vs-adaml25e-4/probe/hw}{1.3}
\pndef{e13d/cifar100-20t/uniform/shared_reinit/adaml21e-4-vs-adaml25e-4/probe/n}{5}
\pndef{e13d/cifar100-20t/uniform/shared_reinit/adaml21e-4-vs-adaml25e-4/probe/p}{$<$0.001}
\pndef{e13d/cifar100-20t/uniform/shared_reinit/adaml21e-4-vs-adaml25e-4/probe/wins}{5/5}
\pndef{e13d/cifar100-20t/uniform/shared_reinit/adaml25e-4-vs-adam0/acc/ci}{[$-$7.1, $-$3.1]}
\pndef{e13d/cifar100-20t/uniform/shared_reinit/adaml25e-4-vs-adam0/acc/diff}{$-$5.1}
\pndef{e13d/cifar100-20t/uniform/shared_reinit/adaml25e-4-vs-adam0/acc/hw}{2.0}
\pndef{e13d/cifar100-20t/uniform/shared_reinit/adaml25e-4-vs-adam0/acc/n}{5}
\pndef{e13d/cifar100-20t/uniform/shared_reinit/adaml25e-4-vs-adam0/acc/p}{0.002}
\pndef{e13d/cifar100-20t/uniform/shared_reinit/adaml25e-4-vs-adam0/acc/wins}{0/5}
\pndef{e13d/cifar100-20t/uniform/shared_reinit/adaml25e-4-vs-adam0/probe/ci}{[$-$9.4, $-$7.7]}
\pndef{e13d/cifar100-20t/uniform/shared_reinit/adaml25e-4-vs-adam0/probe/diff}{$-$8.6}
\pndef{e13d/cifar100-20t/uniform/shared_reinit/adaml25e-4-vs-adam0/probe/hw}{0.8}
\pndef{e13d/cifar100-20t/uniform/shared_reinit/adaml25e-4-vs-adam0/probe/n}{5}
\pndef{e13d/cifar100-20t/uniform/shared_reinit/adaml25e-4-vs-adam0/probe/p}{$<$0.001}
\pndef{e13d/cifar100-20t/uniform/shared_reinit/adaml25e-4-vs-adam0/probe/wins}{0/5}
\pndef{e13d/cifar100-20t/uniform/shared_reinit/adaml25e-4-vs-adaml21e-4/acc/ci}{[$-$2.1, $+$3.1]}
\pndef{e13d/cifar100-20t/uniform/shared_reinit/adaml25e-4-vs-adaml21e-4/acc/diff}{$+$0.5}
\pndef{e13d/cifar100-20t/uniform/shared_reinit/adaml25e-4-vs-adaml21e-4/acc/hw}{2.6}
\pndef{e13d/cifar100-20t/uniform/shared_reinit/adaml25e-4-vs-adaml21e-4/acc/n}{5}
\pndef{e13d/cifar100-20t/uniform/shared_reinit/adaml25e-4-vs-adaml21e-4/acc/p}{0.619}
\pndef{e13d/cifar100-20t/uniform/shared_reinit/adaml25e-4-vs-adaml21e-4/acc/wins}{2/5}
\pndef{e13d/cifar100-20t/uniform/shared_reinit/adaml25e-4-vs-adaml21e-4/probe/ci}{[$-$6.7, $-$4.2]}
\pndef{e13d/cifar100-20t/uniform/shared_reinit/adaml25e-4-vs-adaml21e-4/probe/diff}{$-$5.5}
\pndef{e13d/cifar100-20t/uniform/shared_reinit/adaml25e-4-vs-adaml21e-4/probe/hw}{1.3}
\pndef{e13d/cifar100-20t/uniform/shared_reinit/adaml25e-4-vs-adaml21e-4/probe/n}{5}
\pndef{e13d/cifar100-20t/uniform/shared_reinit/adaml25e-4-vs-adaml21e-4/probe/p}{$<$0.001}
\pndef{e13d/cifar100-20t/uniform/shared_reinit/adaml25e-4-vs-adaml21e-4/probe/wins}{0/5}
\pndef{e13d/cifar100-5t/der/shared/adaml21e-4-vs-adam0/acc/ci}{[$-$3.3, $-$1.6]}
\pndef{e13d/cifar100-5t/der/shared/adaml21e-4-vs-adam0/acc/diff}{$-$2.4}
\pndef{e13d/cifar100-5t/der/shared/adaml21e-4-vs-adam0/acc/hw}{0.9}
\pndef{e13d/cifar100-5t/der/shared/adaml21e-4-vs-adam0/acc/n}{5}
\pndef{e13d/cifar100-5t/der/shared/adaml21e-4-vs-adam0/acc/p}{0.002}
\pndef{e13d/cifar100-5t/der/shared/adaml21e-4-vs-adam0/acc/wins}{0/5}
\pndef{e13d/cifar100-5t/der/shared/adaml21e-4-vs-adam0/probe/ci}{[$-$2.4, $+$0.4]}
\pndef{e13d/cifar100-5t/der/shared/adaml21e-4-vs-adam0/probe/diff}{$-$1.0}
\pndef{e13d/cifar100-5t/der/shared/adaml21e-4-vs-adam0/probe/hw}{1.4}
\pndef{e13d/cifar100-5t/der/shared/adaml21e-4-vs-adam0/probe/n}{5}
\pndef{e13d/cifar100-5t/der/shared/adaml21e-4-vs-adam0/probe/p}{0.112}
\pndef{e13d/cifar100-5t/der/shared/adaml21e-4-vs-adam0/probe/wins}{1/5}
\pndef{e13d/cifar100-5t/der/shared/adaml21e-4-vs-adaml25e-4/acc/ci}{[$+$2.6, $+$4.2]}
\pndef{e13d/cifar100-5t/der/shared/adaml21e-4-vs-adaml25e-4/acc/diff}{$+$3.4}
\pndef{e13d/cifar100-5t/der/shared/adaml21e-4-vs-adaml25e-4/acc/hw}{0.8}
\pndef{e13d/cifar100-5t/der/shared/adaml21e-4-vs-adaml25e-4/acc/n}{5}
\pndef{e13d/cifar100-5t/der/shared/adaml21e-4-vs-adaml25e-4/acc/p}{$<$0.001}
\pndef{e13d/cifar100-5t/der/shared/adaml21e-4-vs-adaml25e-4/acc/wins}{5/5}
\pndef{e13d/cifar100-5t/der/shared/adaml21e-4-vs-adaml25e-4/probe/ci}{[$+$0.6, $+$4.2]}
\pndef{e13d/cifar100-5t/der/shared/adaml21e-4-vs-adaml25e-4/probe/diff}{$+$2.4}
\pndef{e13d/cifar100-5t/der/shared/adaml21e-4-vs-adaml25e-4/probe/hw}{1.8}
\pndef{e13d/cifar100-5t/der/shared/adaml21e-4-vs-adaml25e-4/probe/n}{5}
\pndef{e13d/cifar100-5t/der/shared/adaml21e-4-vs-adaml25e-4/probe/p}{0.022}
\pndef{e13d/cifar100-5t/der/shared/adaml21e-4-vs-adaml25e-4/probe/wins}{5/5}
\pndef{e13d/cifar100-5t/der/shared/adaml21e-4-vs-adamw0.05/acc/ci}{[$-$4.1, $-$2.2]}
\pndef{e13d/cifar100-5t/der/shared/adaml21e-4-vs-adamw0.05/acc/diff}{$-$3.2}
\pndef{e13d/cifar100-5t/der/shared/adaml21e-4-vs-adamw0.05/acc/hw}{1.0}
\pndef{e13d/cifar100-5t/der/shared/adaml21e-4-vs-adamw0.05/acc/n}{5}
\pndef{e13d/cifar100-5t/der/shared/adaml21e-4-vs-adamw0.05/acc/p}{$<$0.001}
\pndef{e13d/cifar100-5t/der/shared/adaml21e-4-vs-adamw0.05/acc/wins}{0/5}
\pndef{e13d/cifar100-5t/der/shared/adaml21e-4-vs-adamw0.05/probe/ci}{[$-$3.0, $+$1.2]}
\pndef{e13d/cifar100-5t/der/shared/adaml21e-4-vs-adamw0.05/probe/diff}{$-$0.9}
\pndef{e13d/cifar100-5t/der/shared/adaml21e-4-vs-adamw0.05/probe/hw}{2.1}
\pndef{e13d/cifar100-5t/der/shared/adaml21e-4-vs-adamw0.05/probe/n}{5}
\pndef{e13d/cifar100-5t/der/shared/adaml21e-4-vs-adamw0.05/probe/p}{0.291}
\pndef{e13d/cifar100-5t/der/shared/adaml21e-4-vs-adamw0.05/probe/wins}{2/5}
\pndef{e13d/cifar100-5t/der/shared/adaml21e-4-vs-sgd1e-4/acc/ci}{[$-$0.9, $+$2.2]}
\pndef{e13d/cifar100-5t/der/shared/adaml21e-4-vs-sgd1e-4/acc/diff}{$+$0.6}
\pndef{e13d/cifar100-5t/der/shared/adaml21e-4-vs-sgd1e-4/acc/hw}{1.6}
\pndef{e13d/cifar100-5t/der/shared/adaml21e-4-vs-sgd1e-4/acc/n}{5}
\pndef{e13d/cifar100-5t/der/shared/adaml21e-4-vs-sgd1e-4/acc/p}{0.314}
\pndef{e13d/cifar100-5t/der/shared/adaml21e-4-vs-sgd1e-4/acc/wins}{4/5}
\pndef{e13d/cifar100-5t/der/shared/adaml21e-4-vs-sgd1e-4/probe/ci}{[$+$5.3, $+$7.4]}
\pndef{e13d/cifar100-5t/der/shared/adaml21e-4-vs-sgd1e-4/probe/diff}{$+$6.3}
\pndef{e13d/cifar100-5t/der/shared/adaml21e-4-vs-sgd1e-4/probe/hw}{1.0}
\pndef{e13d/cifar100-5t/der/shared/adaml21e-4-vs-sgd1e-4/probe/n}{5}
\pndef{e13d/cifar100-5t/der/shared/adaml21e-4-vs-sgd1e-4/probe/p}{$<$0.001}
\pndef{e13d/cifar100-5t/der/shared/adaml21e-4-vs-sgd1e-4/probe/wins}{5/5}
\pndef{e13d/cifar100-5t/der/shared/adaml25e-4-vs-adam0/acc/ci}{[$-$6.9, $-$4.8]}
\pndef{e13d/cifar100-5t/der/shared/adaml25e-4-vs-adam0/acc/diff}{$-$5.8}
\pndef{e13d/cifar100-5t/der/shared/adaml25e-4-vs-adam0/acc/hw}{1.0}
\pndef{e13d/cifar100-5t/der/shared/adaml25e-4-vs-adam0/acc/n}{5}
\pndef{e13d/cifar100-5t/der/shared/adaml25e-4-vs-adam0/acc/p}{$<$0.001}
\pndef{e13d/cifar100-5t/der/shared/adaml25e-4-vs-adam0/acc/wins}{0/5}
\pndef{e13d/cifar100-5t/der/shared/adaml25e-4-vs-adam0/probe/ci}{[$-$4.8, $-$2.0]}
\pndef{e13d/cifar100-5t/der/shared/adaml25e-4-vs-adam0/probe/diff}{$-$3.4}
\pndef{e13d/cifar100-5t/der/shared/adaml25e-4-vs-adam0/probe/hw}{1.4}
\pndef{e13d/cifar100-5t/der/shared/adaml25e-4-vs-adam0/probe/n}{5}
\pndef{e13d/cifar100-5t/der/shared/adaml25e-4-vs-adam0/probe/p}{0.003}
\pndef{e13d/cifar100-5t/der/shared/adaml25e-4-vs-adam0/probe/wins}{0/5}
\pndef{e13d/cifar100-5t/der/shared/adaml25e-4-vs-adaml21e-4/acc/ci}{[$-$4.2, $-$2.6]}
\pndef{e13d/cifar100-5t/der/shared/adaml25e-4-vs-adaml21e-4/acc/diff}{$-$3.4}
\pndef{e13d/cifar100-5t/der/shared/adaml25e-4-vs-adaml21e-4/acc/hw}{0.8}
\pndef{e13d/cifar100-5t/der/shared/adaml25e-4-vs-adaml21e-4/acc/n}{5}
\pndef{e13d/cifar100-5t/der/shared/adaml25e-4-vs-adaml21e-4/acc/p}{$<$0.001}
\pndef{e13d/cifar100-5t/der/shared/adaml25e-4-vs-adaml21e-4/acc/wins}{0/5}
\pndef{e13d/cifar100-5t/der/shared/adaml25e-4-vs-adaml21e-4/probe/ci}{[$-$4.2, $-$0.6]}
\pndef{e13d/cifar100-5t/der/shared/adaml25e-4-vs-adaml21e-4/probe/diff}{$-$2.4}
\pndef{e13d/cifar100-5t/der/shared/adaml25e-4-vs-adaml21e-4/probe/hw}{1.8}
\pndef{e13d/cifar100-5t/der/shared/adaml25e-4-vs-adaml21e-4/probe/n}{5}
\pndef{e13d/cifar100-5t/der/shared/adaml25e-4-vs-adaml21e-4/probe/p}{0.022}
\pndef{e13d/cifar100-5t/der/shared/adaml25e-4-vs-adaml21e-4/probe/wins}{0/5}
\pndef{e13d/cifar100-5t/der/shared/adaml25e-4-vs-adamw0.05/acc/ci}{[$-$7.9, $-$5.3]}
\pndef{e13d/cifar100-5t/der/shared/adaml25e-4-vs-adamw0.05/acc/diff}{$-$6.6}
\pndef{e13d/cifar100-5t/der/shared/adaml25e-4-vs-adamw0.05/acc/hw}{1.3}
\pndef{e13d/cifar100-5t/der/shared/adaml25e-4-vs-adamw0.05/acc/n}{5}
\pndef{e13d/cifar100-5t/der/shared/adaml25e-4-vs-adamw0.05/acc/p}{$<$0.001}
\pndef{e13d/cifar100-5t/der/shared/adaml25e-4-vs-adamw0.05/acc/wins}{0/5}
\pndef{e13d/cifar100-5t/der/shared/adaml25e-4-vs-adamw0.05/probe/ci}{[$-$5.3, $-$1.2]}
\pndef{e13d/cifar100-5t/der/shared/adaml25e-4-vs-adamw0.05/probe/diff}{$-$3.3}
\pndef{e13d/cifar100-5t/der/shared/adaml25e-4-vs-adamw0.05/probe/hw}{2.0}
\pndef{e13d/cifar100-5t/der/shared/adaml25e-4-vs-adamw0.05/probe/n}{5}
\pndef{e13d/cifar100-5t/der/shared/adaml25e-4-vs-adamw0.05/probe/p}{0.011}
\pndef{e13d/cifar100-5t/der/shared/adaml25e-4-vs-adamw0.05/probe/wins}{0/5}
\pndef{e13d/cifar100-5t/der/shared/adaml25e-4-vs-sgd1e-4/acc/ci}{[$-$4.6, $-$0.9]}
\pndef{e13d/cifar100-5t/der/shared/adaml25e-4-vs-sgd1e-4/acc/diff}{$-$2.8}
\pndef{e13d/cifar100-5t/der/shared/adaml25e-4-vs-sgd1e-4/acc/hw}{1.8}
\pndef{e13d/cifar100-5t/der/shared/adaml25e-4-vs-sgd1e-4/acc/n}{5}
\pndef{e13d/cifar100-5t/der/shared/adaml25e-4-vs-sgd1e-4/acc/p}{0.013}
\pndef{e13d/cifar100-5t/der/shared/adaml25e-4-vs-sgd1e-4/acc/wins}{0/5}
\pndef{e13d/cifar100-5t/der/shared/adaml25e-4-vs-sgd1e-4/probe/ci}{[$+$2.6, $+$5.3]}
\pndef{e13d/cifar100-5t/der/shared/adaml25e-4-vs-sgd1e-4/probe/diff}{$+$3.9}
\pndef{e13d/cifar100-5t/der/shared/adaml25e-4-vs-sgd1e-4/probe/hw}{1.4}
\pndef{e13d/cifar100-5t/der/shared/adaml25e-4-vs-sgd1e-4/probe/n}{5}
\pndef{e13d/cifar100-5t/der/shared/adaml25e-4-vs-sgd1e-4/probe/p}{0.001}
\pndef{e13d/cifar100-5t/der/shared/adaml25e-4-vs-sgd1e-4/probe/wins}{5/5}
\pndef{e13d/cifar100-5t/der/shared/adamw0.05-vs-adam0/acc/ci}{[$+$0.2, $+$1.3]}
\pndef{e13d/cifar100-5t/der/shared/adamw0.05-vs-adam0/acc/diff}{$+$0.7}
\pndef{e13d/cifar100-5t/der/shared/adamw0.05-vs-adam0/acc/hw}{0.5}
\pndef{e13d/cifar100-5t/der/shared/adamw0.05-vs-adam0/acc/n}{5}
\pndef{e13d/cifar100-5t/der/shared/adamw0.05-vs-adam0/acc/p}{0.018}
\pndef{e13d/cifar100-5t/der/shared/adamw0.05-vs-adam0/acc/wins}{5/5}
\pndef{e13d/cifar100-5t/der/shared/adamw0.05-vs-adam0/probe/ci}{[$-$1.2, $+$1.0]}
\pndef{e13d/cifar100-5t/der/shared/adamw0.05-vs-adam0/probe/diff}{$-$0.1}
\pndef{e13d/cifar100-5t/der/shared/adamw0.05-vs-adam0/probe/hw}{1.1}
\pndef{e13d/cifar100-5t/der/shared/adamw0.05-vs-adam0/probe/n}{5}
\pndef{e13d/cifar100-5t/der/shared/adamw0.05-vs-adam0/probe/p}{0.811}
\pndef{e13d/cifar100-5t/der/shared/adamw0.05-vs-adam0/probe/wins}{3/5}
\pndef{e13d/cifar100-5t/der/shared/adamw0.05-vs-adaml21e-4/acc/ci}{[$+$2.2, $+$4.1]}
\pndef{e13d/cifar100-5t/der/shared/adamw0.05-vs-adaml21e-4/acc/diff}{$+$3.2}
\pndef{e13d/cifar100-5t/der/shared/adamw0.05-vs-adaml21e-4/acc/hw}{1.0}
\pndef{e13d/cifar100-5t/der/shared/adamw0.05-vs-adaml21e-4/acc/n}{5}
\pndef{e13d/cifar100-5t/der/shared/adamw0.05-vs-adaml21e-4/acc/p}{$<$0.001}
\pndef{e13d/cifar100-5t/der/shared/adamw0.05-vs-adaml21e-4/acc/wins}{5/5}
\pndef{e13d/cifar100-5t/der/shared/adamw0.05-vs-adaml21e-4/probe/ci}{[$-$1.2, $+$3.0]}
\pndef{e13d/cifar100-5t/der/shared/adamw0.05-vs-adaml21e-4/probe/diff}{$+$0.9}
\pndef{e13d/cifar100-5t/der/shared/adamw0.05-vs-adaml21e-4/probe/hw}{2.1}
\pndef{e13d/cifar100-5t/der/shared/adamw0.05-vs-adaml21e-4/probe/n}{5}
\pndef{e13d/cifar100-5t/der/shared/adamw0.05-vs-adaml21e-4/probe/p}{0.291}
\pndef{e13d/cifar100-5t/der/shared/adamw0.05-vs-adaml21e-4/probe/wins}{3/5}
\pndef{e13d/cifar100-5t/der/shared/adamw0.05-vs-adaml25e-4/acc/ci}{[$+$5.3, $+$7.9]}
\pndef{e13d/cifar100-5t/der/shared/adamw0.05-vs-adaml25e-4/acc/diff}{$+$6.6}
\pndef{e13d/cifar100-5t/der/shared/adamw0.05-vs-adaml25e-4/acc/hw}{1.3}
\pndef{e13d/cifar100-5t/der/shared/adamw0.05-vs-adaml25e-4/acc/n}{5}
\pndef{e13d/cifar100-5t/der/shared/adamw0.05-vs-adaml25e-4/acc/p}{$<$0.001}
\pndef{e13d/cifar100-5t/der/shared/adamw0.05-vs-adaml25e-4/acc/wins}{5/5}
\pndef{e13d/cifar100-5t/der/shared/adamw0.05-vs-adaml25e-4/probe/ci}{[$+$1.2, $+$5.3]}
\pndef{e13d/cifar100-5t/der/shared/adamw0.05-vs-adaml25e-4/probe/diff}{$+$3.3}
\pndef{e13d/cifar100-5t/der/shared/adamw0.05-vs-adaml25e-4/probe/hw}{2.0}
\pndef{e13d/cifar100-5t/der/shared/adamw0.05-vs-adaml25e-4/probe/n}{5}
\pndef{e13d/cifar100-5t/der/shared/adamw0.05-vs-adaml25e-4/probe/p}{0.011}
\pndef{e13d/cifar100-5t/der/shared/adamw0.05-vs-adaml25e-4/probe/wins}{5/5}
\pndef{e13d/cifar100-5t/der/shared/adamw0.05-vs-sgd1e-4/acc/ci}{[$+$1.7, $+$5.9]}
\pndef{e13d/cifar100-5t/der/shared/adamw0.05-vs-sgd1e-4/acc/diff}{$+$3.8}
\pndef{e13d/cifar100-5t/der/shared/adamw0.05-vs-sgd1e-4/acc/hw}{2.1}
\pndef{e13d/cifar100-5t/der/shared/adamw0.05-vs-sgd1e-4/acc/n}{5}
\pndef{e13d/cifar100-5t/der/shared/adamw0.05-vs-sgd1e-4/acc/p}{0.007}
\pndef{e13d/cifar100-5t/der/shared/adamw0.05-vs-sgd1e-4/acc/wins}{5/5}
\pndef{e13d/cifar100-5t/der/shared/adamw0.05-vs-sgd1e-4/probe/ci}{[$+$5.9, $+$8.5]}
\pndef{e13d/cifar100-5t/der/shared/adamw0.05-vs-sgd1e-4/probe/diff}{$+$7.2}
\pndef{e13d/cifar100-5t/der/shared/adamw0.05-vs-sgd1e-4/probe/hw}{1.3}
\pndef{e13d/cifar100-5t/der/shared/adamw0.05-vs-sgd1e-4/probe/n}{5}
\pndef{e13d/cifar100-5t/der/shared/adamw0.05-vs-sgd1e-4/probe/p}{$<$0.001}
\pndef{e13d/cifar100-5t/der/shared/adamw0.05-vs-sgd1e-4/probe/wins}{5/5}
\pndef{e13d/cifar100-5t/er/shared/adaml21e-4-vs-adam0/acc/ci}{[$-$5.2, $-$3.4]}
\pndef{e13d/cifar100-5t/er/shared/adaml21e-4-vs-adam0/acc/diff}{$-$4.3}
\pndef{e13d/cifar100-5t/er/shared/adaml21e-4-vs-adam0/acc/hw}{0.9}
\pndef{e13d/cifar100-5t/er/shared/adaml21e-4-vs-adam0/acc/n}{5}
\pndef{e13d/cifar100-5t/er/shared/adaml21e-4-vs-adam0/acc/p}{$<$0.001}
\pndef{e13d/cifar100-5t/er/shared/adaml21e-4-vs-adam0/acc/wins}{0/5}
\pndef{e13d/cifar100-5t/er/shared/adaml21e-4-vs-adam0/probe/ci}{[$-$3.5, $-$2.3]}
\pndef{e13d/cifar100-5t/er/shared/adaml21e-4-vs-adam0/probe/diff}{$-$2.9}
\pndef{e13d/cifar100-5t/er/shared/adaml21e-4-vs-adam0/probe/hw}{0.6}
\pndef{e13d/cifar100-5t/er/shared/adaml21e-4-vs-adam0/probe/n}{5}
\pndef{e13d/cifar100-5t/er/shared/adaml21e-4-vs-adam0/probe/p}{$<$0.001}
\pndef{e13d/cifar100-5t/er/shared/adaml21e-4-vs-adam0/probe/wins}{0/5}
\pndef{e13d/cifar100-5t/er/shared/adaml21e-4-vs-adaml25e-4/acc/ci}{[$+$2.9, $+$5.3]}
\pndef{e13d/cifar100-5t/er/shared/adaml21e-4-vs-adaml25e-4/acc/diff}{$+$4.1}
\pndef{e13d/cifar100-5t/er/shared/adaml21e-4-vs-adaml25e-4/acc/hw}{1.2}
\pndef{e13d/cifar100-5t/er/shared/adaml21e-4-vs-adaml25e-4/acc/n}{5}
\pndef{e13d/cifar100-5t/er/shared/adaml21e-4-vs-adaml25e-4/acc/p}{$<$0.001}
\pndef{e13d/cifar100-5t/er/shared/adaml21e-4-vs-adaml25e-4/acc/wins}{5/5}
\pndef{e13d/cifar100-5t/er/shared/adaml21e-4-vs-adaml25e-4/probe/ci}{[$+$1.2, $+$3.7]}
\pndef{e13d/cifar100-5t/er/shared/adaml21e-4-vs-adaml25e-4/probe/diff}{$+$2.5}
\pndef{e13d/cifar100-5t/er/shared/adaml21e-4-vs-adaml25e-4/probe/hw}{1.3}
\pndef{e13d/cifar100-5t/er/shared/adaml21e-4-vs-adaml25e-4/probe/n}{5}
\pndef{e13d/cifar100-5t/er/shared/adaml21e-4-vs-adaml25e-4/probe/p}{0.005}
\pndef{e13d/cifar100-5t/er/shared/adaml21e-4-vs-adaml25e-4/probe/wins}{5/5}
\pndef{e13d/cifar100-5t/er/shared/adaml21e-4-vs-adamw0.05/acc/ci}{[$-$5.2, $-$2.5]}
\pndef{e13d/cifar100-5t/er/shared/adaml21e-4-vs-adamw0.05/acc/diff}{$-$3.9}
\pndef{e13d/cifar100-5t/er/shared/adaml21e-4-vs-adamw0.05/acc/hw}{1.3}
\pndef{e13d/cifar100-5t/er/shared/adaml21e-4-vs-adamw0.05/acc/n}{5}
\pndef{e13d/cifar100-5t/er/shared/adaml21e-4-vs-adamw0.05/acc/p}{0.001}
\pndef{e13d/cifar100-5t/er/shared/adaml21e-4-vs-adamw0.05/acc/wins}{0/5}
\pndef{e13d/cifar100-5t/er/shared/adaml21e-4-vs-adamw0.05/probe/ci}{[$-$3.3, $-$1.0]}
\pndef{e13d/cifar100-5t/er/shared/adaml21e-4-vs-adamw0.05/probe/diff}{$-$2.2}
\pndef{e13d/cifar100-5t/er/shared/adaml21e-4-vs-adamw0.05/probe/hw}{1.1}
\pndef{e13d/cifar100-5t/er/shared/adaml21e-4-vs-adamw0.05/probe/n}{5}
\pndef{e13d/cifar100-5t/er/shared/adaml21e-4-vs-adamw0.05/probe/p}{0.006}
\pndef{e13d/cifar100-5t/er/shared/adaml21e-4-vs-adamw0.05/probe/wins}{0/5}
\pndef{e13d/cifar100-5t/er/shared/adaml21e-4-vs-sgd1e-4/acc/ci}{[$-$3.1, $-$1.6]}
\pndef{e13d/cifar100-5t/er/shared/adaml21e-4-vs-sgd1e-4/acc/diff}{$-$2.3}
\pndef{e13d/cifar100-5t/er/shared/adaml21e-4-vs-sgd1e-4/acc/hw}{0.8}
\pndef{e13d/cifar100-5t/er/shared/adaml21e-4-vs-sgd1e-4/acc/n}{5}
\pndef{e13d/cifar100-5t/er/shared/adaml21e-4-vs-sgd1e-4/acc/p}{0.001}
\pndef{e13d/cifar100-5t/er/shared/adaml21e-4-vs-sgd1e-4/acc/wins}{0/5}
\pndef{e13d/cifar100-5t/er/shared/adaml21e-4-vs-sgd1e-4/probe/ci}{[$+$1.5, $+$3.4]}
\pndef{e13d/cifar100-5t/er/shared/adaml21e-4-vs-sgd1e-4/probe/diff}{$+$2.4}
\pndef{e13d/cifar100-5t/er/shared/adaml21e-4-vs-sgd1e-4/probe/hw}{1.0}
\pndef{e13d/cifar100-5t/er/shared/adaml21e-4-vs-sgd1e-4/probe/n}{5}
\pndef{e13d/cifar100-5t/er/shared/adaml21e-4-vs-sgd1e-4/probe/p}{0.002}
\pndef{e13d/cifar100-5t/er/shared/adaml21e-4-vs-sgd1e-4/probe/wins}{5/5}
\pndef{e13d/cifar100-5t/er/shared/adaml25e-4-vs-adam0/acc/ci}{[$-$9.4, $-$7.4]}
\pndef{e13d/cifar100-5t/er/shared/adaml25e-4-vs-adam0/acc/diff}{$-$8.4}
\pndef{e13d/cifar100-5t/er/shared/adaml25e-4-vs-adam0/acc/hw}{1.0}
\pndef{e13d/cifar100-5t/er/shared/adaml25e-4-vs-adam0/acc/n}{5}
\pndef{e13d/cifar100-5t/er/shared/adaml25e-4-vs-adam0/acc/p}{$<$0.001}
\pndef{e13d/cifar100-5t/er/shared/adaml25e-4-vs-adam0/acc/wins}{0/5}
\pndef{e13d/cifar100-5t/er/shared/adaml25e-4-vs-adam0/probe/ci}{[$-$6.3, $-$4.5]}
\pndef{e13d/cifar100-5t/er/shared/adaml25e-4-vs-adam0/probe/diff}{$-$5.4}
\pndef{e13d/cifar100-5t/er/shared/adaml25e-4-vs-adam0/probe/hw}{0.9}
\pndef{e13d/cifar100-5t/er/shared/adaml25e-4-vs-adam0/probe/n}{5}
\pndef{e13d/cifar100-5t/er/shared/adaml25e-4-vs-adam0/probe/p}{$<$0.001}
\pndef{e13d/cifar100-5t/er/shared/adaml25e-4-vs-adam0/probe/wins}{0/5}
\pndef{e13d/cifar100-5t/er/shared/adaml25e-4-vs-adaml21e-4/acc/ci}{[$-$5.3, $-$2.9]}
\pndef{e13d/cifar100-5t/er/shared/adaml25e-4-vs-adaml21e-4/acc/diff}{$-$4.1}
\pndef{e13d/cifar100-5t/er/shared/adaml25e-4-vs-adaml21e-4/acc/hw}{1.2}
\pndef{e13d/cifar100-5t/er/shared/adaml25e-4-vs-adaml21e-4/acc/n}{5}
\pndef{e13d/cifar100-5t/er/shared/adaml25e-4-vs-adaml21e-4/acc/p}{$<$0.001}
\pndef{e13d/cifar100-5t/er/shared/adaml25e-4-vs-adaml21e-4/acc/wins}{0/5}
\pndef{e13d/cifar100-5t/er/shared/adaml25e-4-vs-adaml21e-4/probe/ci}{[$-$3.7, $-$1.2]}
\pndef{e13d/cifar100-5t/er/shared/adaml25e-4-vs-adaml21e-4/probe/diff}{$-$2.5}
\pndef{e13d/cifar100-5t/er/shared/adaml25e-4-vs-adaml21e-4/probe/hw}{1.3}
\pndef{e13d/cifar100-5t/er/shared/adaml25e-4-vs-adaml21e-4/probe/n}{5}
\pndef{e13d/cifar100-5t/er/shared/adaml25e-4-vs-adaml21e-4/probe/p}{0.005}
\pndef{e13d/cifar100-5t/er/shared/adaml25e-4-vs-adaml21e-4/probe/wins}{0/5}
\pndef{e13d/cifar100-5t/er/shared/adaml25e-4-vs-adamw0.05/acc/ci}{[$-$9.7, $-$6.2]}
\pndef{e13d/cifar100-5t/er/shared/adaml25e-4-vs-adamw0.05/acc/diff}{$-$8.0}
\pndef{e13d/cifar100-5t/er/shared/adaml25e-4-vs-adamw0.05/acc/hw}{1.7}
\pndef{e13d/cifar100-5t/er/shared/adaml25e-4-vs-adamw0.05/acc/n}{5}
\pndef{e13d/cifar100-5t/er/shared/adaml25e-4-vs-adamw0.05/acc/p}{$<$0.001}
\pndef{e13d/cifar100-5t/er/shared/adaml25e-4-vs-adamw0.05/acc/wins}{0/5}
\pndef{e13d/cifar100-5t/er/shared/adaml25e-4-vs-adamw0.05/probe/ci}{[$-$5.9, $-$3.4]}
\pndef{e13d/cifar100-5t/er/shared/adaml25e-4-vs-adamw0.05/probe/diff}{$-$4.6}
\pndef{e13d/cifar100-5t/er/shared/adaml25e-4-vs-adamw0.05/probe/hw}{1.3}
\pndef{e13d/cifar100-5t/er/shared/adaml25e-4-vs-adamw0.05/probe/n}{5}
\pndef{e13d/cifar100-5t/er/shared/adaml25e-4-vs-adamw0.05/probe/p}{$<$0.001}
\pndef{e13d/cifar100-5t/er/shared/adaml25e-4-vs-adamw0.05/probe/wins}{0/5}
\pndef{e13d/cifar100-5t/er/shared/adaml25e-4-vs-sgd1e-4/acc/ci}{[$-$8.1, $-$4.8]}
\pndef{e13d/cifar100-5t/er/shared/adaml25e-4-vs-sgd1e-4/acc/diff}{$-$6.4}
\pndef{e13d/cifar100-5t/er/shared/adaml25e-4-vs-sgd1e-4/acc/hw}{1.6}
\pndef{e13d/cifar100-5t/er/shared/adaml25e-4-vs-sgd1e-4/acc/n}{5}
\pndef{e13d/cifar100-5t/er/shared/adaml25e-4-vs-sgd1e-4/acc/p}{$<$0.001}
\pndef{e13d/cifar100-5t/er/shared/adaml25e-4-vs-sgd1e-4/acc/wins}{0/5}
\pndef{e13d/cifar100-5t/er/shared/adaml25e-4-vs-sgd1e-4/probe/ci}{[$-$1.2, $+$1.2]}
\pndef{e13d/cifar100-5t/er/shared/adaml25e-4-vs-sgd1e-4/probe/diff}{0.0}
\pndef{e13d/cifar100-5t/er/shared/adaml25e-4-vs-sgd1e-4/probe/hw}{1.2}
\pndef{e13d/cifar100-5t/er/shared/adaml25e-4-vs-sgd1e-4/probe/n}{5}
\pndef{e13d/cifar100-5t/er/shared/adaml25e-4-vs-sgd1e-4/probe/p}{0.945}
\pndef{e13d/cifar100-5t/er/shared/adaml25e-4-vs-sgd1e-4/probe/wins}{2/5}
\pndef{e13d/cifar100-5t/er/shared/adamw0.05-vs-adam0/acc/ci}{[$-$1.6, $+$0.7]}
\pndef{e13d/cifar100-5t/er/shared/adamw0.05-vs-adam0/acc/diff}{$-$0.4}
\pndef{e13d/cifar100-5t/er/shared/adamw0.05-vs-adam0/acc/hw}{1.2}
\pndef{e13d/cifar100-5t/er/shared/adamw0.05-vs-adam0/acc/n}{5}
\pndef{e13d/cifar100-5t/er/shared/adamw0.05-vs-adam0/acc/p}{0.362}
\pndef{e13d/cifar100-5t/er/shared/adamw0.05-vs-adam0/acc/wins}{1/5}
\pndef{e13d/cifar100-5t/er/shared/adamw0.05-vs-adam0/probe/ci}{[$-$1.4, $-$0.1]}
\pndef{e13d/cifar100-5t/er/shared/adamw0.05-vs-adam0/probe/diff}{$-$0.7}
\pndef{e13d/cifar100-5t/er/shared/adamw0.05-vs-adam0/probe/hw}{0.6}
\pndef{e13d/cifar100-5t/er/shared/adamw0.05-vs-adam0/probe/n}{5}
\pndef{e13d/cifar100-5t/er/shared/adamw0.05-vs-adam0/probe/p}{0.034}
\pndef{e13d/cifar100-5t/er/shared/adamw0.05-vs-adam0/probe/wins}{0/5}
\pndef{e13d/cifar100-5t/er/shared/adamw0.05-vs-adaml21e-4/acc/ci}{[$+$2.5, $+$5.2]}
\pndef{e13d/cifar100-5t/er/shared/adamw0.05-vs-adaml21e-4/acc/diff}{$+$3.9}
\pndef{e13d/cifar100-5t/er/shared/adamw0.05-vs-adaml21e-4/acc/hw}{1.3}
\pndef{e13d/cifar100-5t/er/shared/adamw0.05-vs-adaml21e-4/acc/n}{5}
\pndef{e13d/cifar100-5t/er/shared/adamw0.05-vs-adaml21e-4/acc/p}{0.001}
\pndef{e13d/cifar100-5t/er/shared/adamw0.05-vs-adaml21e-4/acc/wins}{5/5}
\pndef{e13d/cifar100-5t/er/shared/adamw0.05-vs-adaml21e-4/probe/ci}{[$+$1.0, $+$3.3]}
\pndef{e13d/cifar100-5t/er/shared/adamw0.05-vs-adaml21e-4/probe/diff}{$+$2.2}
\pndef{e13d/cifar100-5t/er/shared/adamw0.05-vs-adaml21e-4/probe/hw}{1.1}
\pndef{e13d/cifar100-5t/er/shared/adamw0.05-vs-adaml21e-4/probe/n}{5}
\pndef{e13d/cifar100-5t/er/shared/adamw0.05-vs-adaml21e-4/probe/p}{0.006}
\pndef{e13d/cifar100-5t/er/shared/adamw0.05-vs-adaml21e-4/probe/wins}{5/5}
\pndef{e13d/cifar100-5t/er/shared/adamw0.05-vs-adaml25e-4/acc/ci}{[$+$6.2, $+$9.7]}
\pndef{e13d/cifar100-5t/er/shared/adamw0.05-vs-adaml25e-4/acc/diff}{$+$8.0}
\pndef{e13d/cifar100-5t/er/shared/adamw0.05-vs-adaml25e-4/acc/hw}{1.7}
\pndef{e13d/cifar100-5t/er/shared/adamw0.05-vs-adaml25e-4/acc/n}{5}
\pndef{e13d/cifar100-5t/er/shared/adamw0.05-vs-adaml25e-4/acc/p}{$<$0.001}
\pndef{e13d/cifar100-5t/er/shared/adamw0.05-vs-adaml25e-4/acc/wins}{5/5}
\pndef{e13d/cifar100-5t/er/shared/adamw0.05-vs-adaml25e-4/probe/ci}{[$+$3.4, $+$5.9]}
\pndef{e13d/cifar100-5t/er/shared/adamw0.05-vs-adaml25e-4/probe/diff}{$+$4.6}
\pndef{e13d/cifar100-5t/er/shared/adamw0.05-vs-adaml25e-4/probe/hw}{1.3}
\pndef{e13d/cifar100-5t/er/shared/adamw0.05-vs-adaml25e-4/probe/n}{5}
\pndef{e13d/cifar100-5t/er/shared/adamw0.05-vs-adaml25e-4/probe/p}{$<$0.001}
\pndef{e13d/cifar100-5t/er/shared/adamw0.05-vs-adaml25e-4/probe/wins}{5/5}
\pndef{e13d/cifar100-5t/er/shared/adamw0.05-vs-sgd1e-4/acc/ci}{[$+$0.4, $+$2.7]}
\pndef{e13d/cifar100-5t/er/shared/adamw0.05-vs-sgd1e-4/acc/diff}{$+$1.6}
\pndef{e13d/cifar100-5t/er/shared/adamw0.05-vs-sgd1e-4/acc/hw}{1.2}
\pndef{e13d/cifar100-5t/er/shared/adamw0.05-vs-sgd1e-4/acc/n}{5}
\pndef{e13d/cifar100-5t/er/shared/adamw0.05-vs-sgd1e-4/acc/p}{0.022}
\pndef{e13d/cifar100-5t/er/shared/adamw0.05-vs-sgd1e-4/acc/wins}{5/5}
\pndef{e13d/cifar100-5t/er/shared/adamw0.05-vs-sgd1e-4/probe/ci}{[$+$4.0, $+$5.3]}
\pndef{e13d/cifar100-5t/er/shared/adamw0.05-vs-sgd1e-4/probe/diff}{$+$4.6}
\pndef{e13d/cifar100-5t/er/shared/adamw0.05-vs-sgd1e-4/probe/hw}{0.7}
\pndef{e13d/cifar100-5t/er/shared/adamw0.05-vs-sgd1e-4/probe/n}{5}
\pndef{e13d/cifar100-5t/er/shared/adamw0.05-vs-sgd1e-4/probe/p}{$<$0.001}
\pndef{e13d/cifar100-5t/er/shared/adamw0.05-vs-sgd1e-4/probe/wins}{5/5}
\pndef{e13d/cifar100-5t/ewcl100/shared/adaml21e-4-vs-adam0/acc/ci}{[$-$9.1, $-$2.1]}
\pndef{e13d/cifar100-5t/ewcl100/shared/adaml21e-4-vs-adam0/acc/diff}{$-$5.6}
\pndef{e13d/cifar100-5t/ewcl100/shared/adaml21e-4-vs-adam0/acc/hw}{3.5}
\pndef{e13d/cifar100-5t/ewcl100/shared/adaml21e-4-vs-adam0/acc/n}{5}
\pndef{e13d/cifar100-5t/ewcl100/shared/adaml21e-4-vs-adam0/acc/p}{0.012}
\pndef{e13d/cifar100-5t/ewcl100/shared/adaml21e-4-vs-adam0/acc/wins}{0/5}
\pndef{e13d/cifar100-5t/ewcl100/shared/adaml21e-4-vs-adam0/probe/ci}{[$-$2.2, $+$0.4]}
\pndef{e13d/cifar100-5t/ewcl100/shared/adaml21e-4-vs-adam0/probe/diff}{$-$0.9}
\pndef{e13d/cifar100-5t/ewcl100/shared/adaml21e-4-vs-adam0/probe/hw}{1.3}
\pndef{e13d/cifar100-5t/ewcl100/shared/adaml21e-4-vs-adam0/probe/n}{5}
\pndef{e13d/cifar100-5t/ewcl100/shared/adaml21e-4-vs-adam0/probe/p}{0.116}
\pndef{e13d/cifar100-5t/ewcl100/shared/adaml21e-4-vs-adam0/probe/wins}{1/5}
\pndef{e13d/cifar100-5t/ewcl100/shared/adaml21e-4-vs-adaml25e-4/acc/ci}{[$-$3.5, $+$3.1]}
\pndef{e13d/cifar100-5t/ewcl100/shared/adaml21e-4-vs-adaml25e-4/acc/diff}{$-$0.2}
\pndef{e13d/cifar100-5t/ewcl100/shared/adaml21e-4-vs-adaml25e-4/acc/hw}{3.3}
\pndef{e13d/cifar100-5t/ewcl100/shared/adaml21e-4-vs-adaml25e-4/acc/n}{5}
\pndef{e13d/cifar100-5t/ewcl100/shared/adaml21e-4-vs-adaml25e-4/acc/p}{0.879}
\pndef{e13d/cifar100-5t/ewcl100/shared/adaml21e-4-vs-adaml25e-4/acc/wins}{2/5}
\pndef{e13d/cifar100-5t/ewcl100/shared/adaml21e-4-vs-adaml25e-4/probe/ci}{[$-$0.8, $+$1.2]}
\pndef{e13d/cifar100-5t/ewcl100/shared/adaml21e-4-vs-adaml25e-4/probe/diff}{$+$0.2}
\pndef{e13d/cifar100-5t/ewcl100/shared/adaml21e-4-vs-adaml25e-4/probe/hw}{1.0}
\pndef{e13d/cifar100-5t/ewcl100/shared/adaml21e-4-vs-adaml25e-4/probe/n}{5}
\pndef{e13d/cifar100-5t/ewcl100/shared/adaml21e-4-vs-adaml25e-4/probe/p}{0.618}
\pndef{e13d/cifar100-5t/ewcl100/shared/adaml21e-4-vs-adaml25e-4/probe/wins}{3/5}
\pndef{e13d/cifar100-5t/ewcl100/shared/adaml21e-4-vs-adamw0.05/acc/ci}{[$-$10.2, $-$2.3]}
\pndef{e13d/cifar100-5t/ewcl100/shared/adaml21e-4-vs-adamw0.05/acc/diff}{$-$6.2}
\pndef{e13d/cifar100-5t/ewcl100/shared/adaml21e-4-vs-adamw0.05/acc/hw}{4.0}
\pndef{e13d/cifar100-5t/ewcl100/shared/adaml21e-4-vs-adamw0.05/acc/n}{5}
\pndef{e13d/cifar100-5t/ewcl100/shared/adaml21e-4-vs-adamw0.05/acc/p}{0.012}
\pndef{e13d/cifar100-5t/ewcl100/shared/adaml21e-4-vs-adamw0.05/acc/wins}{0/5}
\pndef{e13d/cifar100-5t/ewcl100/shared/adaml21e-4-vs-adamw0.05/probe/ci}{[$-$0.9, $+$1.0]}
\pndef{e13d/cifar100-5t/ewcl100/shared/adaml21e-4-vs-adamw0.05/probe/diff}{$+$0.1}
\pndef{e13d/cifar100-5t/ewcl100/shared/adaml21e-4-vs-adamw0.05/probe/hw}{1.0}
\pndef{e13d/cifar100-5t/ewcl100/shared/adaml21e-4-vs-adamw0.05/probe/n}{5}
\pndef{e13d/cifar100-5t/ewcl100/shared/adaml21e-4-vs-adamw0.05/probe/p}{0.863}
\pndef{e13d/cifar100-5t/ewcl100/shared/adaml21e-4-vs-adamw0.05/probe/wins}{2/5}
\pndef{e13d/cifar100-5t/ewcl100/shared/adaml21e-4-vs-sgd1e-4/acc/ci}{[$-$18.5, $-$8.3]}
\pndef{e13d/cifar100-5t/ewcl100/shared/adaml21e-4-vs-sgd1e-4/acc/diff}{$-$13.4}
\pndef{e13d/cifar100-5t/ewcl100/shared/adaml21e-4-vs-sgd1e-4/acc/hw}{5.1}
\pndef{e13d/cifar100-5t/ewcl100/shared/adaml21e-4-vs-sgd1e-4/acc/n}{5}
\pndef{e13d/cifar100-5t/ewcl100/shared/adaml21e-4-vs-sgd1e-4/acc/p}{0.002}
\pndef{e13d/cifar100-5t/ewcl100/shared/adaml21e-4-vs-sgd1e-4/acc/wins}{0/5}
\pndef{e13d/cifar100-5t/ewcl100/shared/adaml21e-4-vs-sgd1e-4/probe/ci}{[$+$8.3, $+$10.5]}
\pndef{e13d/cifar100-5t/ewcl100/shared/adaml21e-4-vs-sgd1e-4/probe/diff}{$+$9.4}
\pndef{e13d/cifar100-5t/ewcl100/shared/adaml21e-4-vs-sgd1e-4/probe/hw}{1.1}
\pndef{e13d/cifar100-5t/ewcl100/shared/adaml21e-4-vs-sgd1e-4/probe/n}{5}
\pndef{e13d/cifar100-5t/ewcl100/shared/adaml21e-4-vs-sgd1e-4/probe/p}{$<$0.001}
\pndef{e13d/cifar100-5t/ewcl100/shared/adaml21e-4-vs-sgd1e-4/probe/wins}{5/5}
\pndef{e13d/cifar100-5t/ewcl100/shared/adaml25e-4-vs-adam0/acc/ci}{[$-$11.5, $+$0.7]}
\pndef{e13d/cifar100-5t/ewcl100/shared/adaml25e-4-vs-adam0/acc/diff}{$-$5.4}
\pndef{e13d/cifar100-5t/ewcl100/shared/adaml25e-4-vs-adam0/acc/hw}{6.1}
\pndef{e13d/cifar100-5t/ewcl100/shared/adaml25e-4-vs-adam0/acc/n}{5}
\pndef{e13d/cifar100-5t/ewcl100/shared/adaml25e-4-vs-adam0/acc/p}{0.069}
\pndef{e13d/cifar100-5t/ewcl100/shared/adaml25e-4-vs-adam0/acc/wins}{0/5}
\pndef{e13d/cifar100-5t/ewcl100/shared/adaml25e-4-vs-adam0/probe/ci}{[$-$2.7, $+$0.5]}
\pndef{e13d/cifar100-5t/ewcl100/shared/adaml25e-4-vs-adam0/probe/diff}{$-$1.1}
\pndef{e13d/cifar100-5t/ewcl100/shared/adaml25e-4-vs-adam0/probe/hw}{1.6}
\pndef{e13d/cifar100-5t/ewcl100/shared/adaml25e-4-vs-adam0/probe/n}{5}
\pndef{e13d/cifar100-5t/ewcl100/shared/adaml25e-4-vs-adam0/probe/p}{0.123}
\pndef{e13d/cifar100-5t/ewcl100/shared/adaml25e-4-vs-adam0/probe/wins}{1/5}
\pndef{e13d/cifar100-5t/ewcl100/shared/adaml25e-4-vs-adaml21e-4/acc/ci}{[$-$3.1, $+$3.5]}
\pndef{e13d/cifar100-5t/ewcl100/shared/adaml25e-4-vs-adaml21e-4/acc/diff}{$+$0.2}
\pndef{e13d/cifar100-5t/ewcl100/shared/adaml25e-4-vs-adaml21e-4/acc/hw}{3.3}
\pndef{e13d/cifar100-5t/ewcl100/shared/adaml25e-4-vs-adaml21e-4/acc/n}{5}
\pndef{e13d/cifar100-5t/ewcl100/shared/adaml25e-4-vs-adaml21e-4/acc/p}{0.879}
\pndef{e13d/cifar100-5t/ewcl100/shared/adaml25e-4-vs-adaml21e-4/acc/wins}{3/5}
\pndef{e13d/cifar100-5t/ewcl100/shared/adaml25e-4-vs-adaml21e-4/probe/ci}{[$-$1.2, $+$0.8]}
\pndef{e13d/cifar100-5t/ewcl100/shared/adaml25e-4-vs-adaml21e-4/probe/diff}{$-$0.2}
\pndef{e13d/cifar100-5t/ewcl100/shared/adaml25e-4-vs-adaml21e-4/probe/hw}{1.0}
\pndef{e13d/cifar100-5t/ewcl100/shared/adaml25e-4-vs-adaml21e-4/probe/n}{5}
\pndef{e13d/cifar100-5t/ewcl100/shared/adaml25e-4-vs-adaml21e-4/probe/p}{0.618}
\pndef{e13d/cifar100-5t/ewcl100/shared/adaml25e-4-vs-adaml21e-4/probe/wins}{2/5}
\pndef{e13d/cifar100-5t/ewcl100/shared/adaml25e-4-vs-adamw0.05/acc/ci}{[$-$11.8, $-$0.2]}
\pndef{e13d/cifar100-5t/ewcl100/shared/adaml25e-4-vs-adamw0.05/acc/diff}{$-$6.0}
\pndef{e13d/cifar100-5t/ewcl100/shared/adaml25e-4-vs-adamw0.05/acc/hw}{5.8}
\pndef{e13d/cifar100-5t/ewcl100/shared/adaml25e-4-vs-adamw0.05/acc/n}{5}
\pndef{e13d/cifar100-5t/ewcl100/shared/adaml25e-4-vs-adamw0.05/acc/p}{0.044}
\pndef{e13d/cifar100-5t/ewcl100/shared/adaml25e-4-vs-adamw0.05/acc/wins}{0/5}
\pndef{e13d/cifar100-5t/ewcl100/shared/adaml25e-4-vs-adamw0.05/probe/ci}{[$-$1.2, $+$0.9]}
\pndef{e13d/cifar100-5t/ewcl100/shared/adaml25e-4-vs-adamw0.05/probe/diff}{$-$0.1}
\pndef{e13d/cifar100-5t/ewcl100/shared/adaml25e-4-vs-adamw0.05/probe/hw}{1.1}
\pndef{e13d/cifar100-5t/ewcl100/shared/adaml25e-4-vs-adamw0.05/probe/n}{5}
\pndef{e13d/cifar100-5t/ewcl100/shared/adaml25e-4-vs-adamw0.05/probe/p}{0.757}
\pndef{e13d/cifar100-5t/ewcl100/shared/adaml25e-4-vs-adamw0.05/probe/wins}{2/5}
\pndef{e13d/cifar100-5t/ewcl100/shared/adaml25e-4-vs-sgd1e-4/acc/ci}{[$-$17.8, $-$8.7]}
\pndef{e13d/cifar100-5t/ewcl100/shared/adaml25e-4-vs-sgd1e-4/acc/diff}{$-$13.2}
\pndef{e13d/cifar100-5t/ewcl100/shared/adaml25e-4-vs-sgd1e-4/acc/hw}{4.5}
\pndef{e13d/cifar100-5t/ewcl100/shared/adaml25e-4-vs-sgd1e-4/acc/n}{5}
\pndef{e13d/cifar100-5t/ewcl100/shared/adaml25e-4-vs-sgd1e-4/acc/p}{0.001}
\pndef{e13d/cifar100-5t/ewcl100/shared/adaml25e-4-vs-sgd1e-4/acc/wins}{0/5}
\pndef{e13d/cifar100-5t/ewcl100/shared/adaml25e-4-vs-sgd1e-4/probe/ci}{[$+$7.6, $+$10.8]}
\pndef{e13d/cifar100-5t/ewcl100/shared/adaml25e-4-vs-sgd1e-4/probe/diff}{$+$9.2}
\pndef{e13d/cifar100-5t/ewcl100/shared/adaml25e-4-vs-sgd1e-4/probe/hw}{1.6}
\pndef{e13d/cifar100-5t/ewcl100/shared/adaml25e-4-vs-sgd1e-4/probe/n}{5}
\pndef{e13d/cifar100-5t/ewcl100/shared/adaml25e-4-vs-sgd1e-4/probe/p}{$<$0.001}
\pndef{e13d/cifar100-5t/ewcl100/shared/adaml25e-4-vs-sgd1e-4/probe/wins}{5/5}
\pndef{e13d/cifar100-5t/ewcl100/shared/adamw0.05-vs-adam0/acc/ci}{[$-$1.5, $+$2.7]}
\pndef{e13d/cifar100-5t/ewcl100/shared/adamw0.05-vs-adam0/acc/diff}{$+$0.6}
\pndef{e13d/cifar100-5t/ewcl100/shared/adamw0.05-vs-adam0/acc/hw}{2.1}
\pndef{e13d/cifar100-5t/ewcl100/shared/adamw0.05-vs-adam0/acc/n}{5}
\pndef{e13d/cifar100-5t/ewcl100/shared/adamw0.05-vs-adam0/acc/p}{0.451}
\pndef{e13d/cifar100-5t/ewcl100/shared/adamw0.05-vs-adam0/acc/wins}{4/5}
\pndef{e13d/cifar100-5t/ewcl100/shared/adamw0.05-vs-adam0/probe/ci}{[$-$1.6, $-$0.4]}
\pndef{e13d/cifar100-5t/ewcl100/shared/adamw0.05-vs-adam0/probe/diff}{$-$1.0}
\pndef{e13d/cifar100-5t/ewcl100/shared/adamw0.05-vs-adam0/probe/hw}{0.6}
\pndef{e13d/cifar100-5t/ewcl100/shared/adamw0.05-vs-adam0/probe/n}{5}
\pndef{e13d/cifar100-5t/ewcl100/shared/adamw0.05-vs-adam0/probe/p}{0.011}
\pndef{e13d/cifar100-5t/ewcl100/shared/adamw0.05-vs-adam0/probe/wins}{0/5}
\pndef{e13d/cifar100-5t/ewcl100/shared/adamw0.05-vs-adaml21e-4/acc/ci}{[$+$2.3, $+$10.2]}
\pndef{e13d/cifar100-5t/ewcl100/shared/adamw0.05-vs-adaml21e-4/acc/diff}{$+$6.2}
\pndef{e13d/cifar100-5t/ewcl100/shared/adamw0.05-vs-adaml21e-4/acc/hw}{4.0}
\pndef{e13d/cifar100-5t/ewcl100/shared/adamw0.05-vs-adaml21e-4/acc/n}{5}
\pndef{e13d/cifar100-5t/ewcl100/shared/adamw0.05-vs-adaml21e-4/acc/p}{0.012}
\pndef{e13d/cifar100-5t/ewcl100/shared/adamw0.05-vs-adaml21e-4/acc/wins}{5/5}
\pndef{e13d/cifar100-5t/ewcl100/shared/adamw0.05-vs-adaml21e-4/probe/ci}{[$-$1.0, $+$0.9]}
\pndef{e13d/cifar100-5t/ewcl100/shared/adamw0.05-vs-adaml21e-4/probe/diff}{$-$0.1}
\pndef{e13d/cifar100-5t/ewcl100/shared/adamw0.05-vs-adaml21e-4/probe/hw}{1.0}
\pndef{e13d/cifar100-5t/ewcl100/shared/adamw0.05-vs-adaml21e-4/probe/n}{5}
\pndef{e13d/cifar100-5t/ewcl100/shared/adamw0.05-vs-adaml21e-4/probe/p}{0.863}
\pndef{e13d/cifar100-5t/ewcl100/shared/adamw0.05-vs-adaml21e-4/probe/wins}{3/5}
\pndef{e13d/cifar100-5t/ewcl100/shared/adamw0.05-vs-adaml25e-4/acc/ci}{[$+$0.2, $+$11.8]}
\pndef{e13d/cifar100-5t/ewcl100/shared/adamw0.05-vs-adaml25e-4/acc/diff}{$+$6.0}
\pndef{e13d/cifar100-5t/ewcl100/shared/adamw0.05-vs-adaml25e-4/acc/hw}{5.8}
\pndef{e13d/cifar100-5t/ewcl100/shared/adamw0.05-vs-adaml25e-4/acc/n}{5}
\pndef{e13d/cifar100-5t/ewcl100/shared/adamw0.05-vs-adaml25e-4/acc/p}{0.044}
\pndef{e13d/cifar100-5t/ewcl100/shared/adamw0.05-vs-adaml25e-4/acc/wins}{5/5}
\pndef{e13d/cifar100-5t/ewcl100/shared/adamw0.05-vs-adaml25e-4/probe/ci}{[$-$0.9, $+$1.2]}
\pndef{e13d/cifar100-5t/ewcl100/shared/adamw0.05-vs-adaml25e-4/probe/diff}{$+$0.1}
\pndef{e13d/cifar100-5t/ewcl100/shared/adamw0.05-vs-adaml25e-4/probe/hw}{1.1}
\pndef{e13d/cifar100-5t/ewcl100/shared/adamw0.05-vs-adaml25e-4/probe/n}{5}
\pndef{e13d/cifar100-5t/ewcl100/shared/adamw0.05-vs-adaml25e-4/probe/p}{0.757}
\pndef{e13d/cifar100-5t/ewcl100/shared/adamw0.05-vs-adaml25e-4/probe/wins}{3/5}
\pndef{e13d/cifar100-5t/ewcl100/shared/adamw0.05-vs-sgd1e-4/acc/ci}{[$-$11.4, $-$2.9]}
\pndef{e13d/cifar100-5t/ewcl100/shared/adamw0.05-vs-sgd1e-4/acc/diff}{$-$7.2}
\pndef{e13d/cifar100-5t/ewcl100/shared/adamw0.05-vs-sgd1e-4/acc/hw}{4.3}
\pndef{e13d/cifar100-5t/ewcl100/shared/adamw0.05-vs-sgd1e-4/acc/n}{5}
\pndef{e13d/cifar100-5t/ewcl100/shared/adamw0.05-vs-sgd1e-4/acc/p}{0.009}
\pndef{e13d/cifar100-5t/ewcl100/shared/adamw0.05-vs-sgd1e-4/acc/wins}{0/5}
\pndef{e13d/cifar100-5t/ewcl100/shared/adamw0.05-vs-sgd1e-4/probe/ci}{[$+$8.7, $+$10.0]}
\pndef{e13d/cifar100-5t/ewcl100/shared/adamw0.05-vs-sgd1e-4/probe/diff}{$+$9.3}
\pndef{e13d/cifar100-5t/ewcl100/shared/adamw0.05-vs-sgd1e-4/probe/hw}{0.7}
\pndef{e13d/cifar100-5t/ewcl100/shared/adamw0.05-vs-sgd1e-4/probe/n}{5}
\pndef{e13d/cifar100-5t/ewcl100/shared/adamw0.05-vs-sgd1e-4/probe/p}{$<$0.001}
\pndef{e13d/cifar100-5t/ewcl100/shared/adamw0.05-vs-sgd1e-4/probe/wins}{5/5}
\pndef{e13d/cifar100-5t/lwf/shared/adaml21e-4-vs-adam0/acc/ci}{[$-$3.7, $-$1.7]}
\pndef{e13d/cifar100-5t/lwf/shared/adaml21e-4-vs-adam0/acc/diff}{$-$2.7}
\pndef{e13d/cifar100-5t/lwf/shared/adaml21e-4-vs-adam0/acc/hw}{1.0}
\pndef{e13d/cifar100-5t/lwf/shared/adaml21e-4-vs-adam0/acc/n}{5}
\pndef{e13d/cifar100-5t/lwf/shared/adaml21e-4-vs-adam0/acc/p}{0.002}
\pndef{e13d/cifar100-5t/lwf/shared/adaml21e-4-vs-adam0/acc/wins}{0/5}
\pndef{e13d/cifar100-5t/lwf/shared/adaml21e-4-vs-adam0/probe/ci}{[$-$1.9, $+$0.3]}
\pndef{e13d/cifar100-5t/lwf/shared/adaml21e-4-vs-adam0/probe/diff}{$-$0.8}
\pndef{e13d/cifar100-5t/lwf/shared/adaml21e-4-vs-adam0/probe/hw}{1.1}
\pndef{e13d/cifar100-5t/lwf/shared/adaml21e-4-vs-adam0/probe/n}{5}
\pndef{e13d/cifar100-5t/lwf/shared/adaml21e-4-vs-adam0/probe/p}{0.113}
\pndef{e13d/cifar100-5t/lwf/shared/adaml21e-4-vs-adam0/probe/wins}{1/5}
\pndef{e13d/cifar100-5t/lwf/shared/adaml21e-4-vs-adaml25e-4/acc/ci}{[$+$2.5, $+$5.3]}
\pndef{e13d/cifar100-5t/lwf/shared/adaml21e-4-vs-adaml25e-4/acc/diff}{$+$3.9}
\pndef{e13d/cifar100-5t/lwf/shared/adaml21e-4-vs-adaml25e-4/acc/hw}{1.4}
\pndef{e13d/cifar100-5t/lwf/shared/adaml21e-4-vs-adaml25e-4/acc/n}{5}
\pndef{e13d/cifar100-5t/lwf/shared/adaml21e-4-vs-adaml25e-4/acc/p}{0.001}
\pndef{e13d/cifar100-5t/lwf/shared/adaml21e-4-vs-adaml25e-4/acc/wins}{5/5}
\pndef{e13d/cifar100-5t/lwf/shared/adaml21e-4-vs-adaml25e-4/probe/ci}{[$-$0.5, $+$1.9]}
\pndef{e13d/cifar100-5t/lwf/shared/adaml21e-4-vs-adaml25e-4/probe/diff}{$+$0.7}
\pndef{e13d/cifar100-5t/lwf/shared/adaml21e-4-vs-adaml25e-4/probe/hw}{1.2}
\pndef{e13d/cifar100-5t/lwf/shared/adaml21e-4-vs-adaml25e-4/probe/n}{5}
\pndef{e13d/cifar100-5t/lwf/shared/adaml21e-4-vs-adaml25e-4/probe/p}{0.168}
\pndef{e13d/cifar100-5t/lwf/shared/adaml21e-4-vs-adaml25e-4/probe/wins}{3/5}
\pndef{e13d/cifar100-5t/lwf/shared/adaml21e-4-vs-adamw0.05/acc/ci}{[$-$3.3, $-$1.5]}
\pndef{e13d/cifar100-5t/lwf/shared/adaml21e-4-vs-adamw0.05/acc/diff}{$-$2.4}
\pndef{e13d/cifar100-5t/lwf/shared/adaml21e-4-vs-adamw0.05/acc/hw}{0.9}
\pndef{e13d/cifar100-5t/lwf/shared/adaml21e-4-vs-adamw0.05/acc/n}{5}
\pndef{e13d/cifar100-5t/lwf/shared/adaml21e-4-vs-adamw0.05/acc/p}{0.002}
\pndef{e13d/cifar100-5t/lwf/shared/adaml21e-4-vs-adamw0.05/acc/wins}{0/5}
\pndef{e13d/cifar100-5t/lwf/shared/adaml21e-4-vs-adamw0.05/probe/ci}{[$-$2.2, $+$0.6]}
\pndef{e13d/cifar100-5t/lwf/shared/adaml21e-4-vs-adamw0.05/probe/diff}{$-$0.8}
\pndef{e13d/cifar100-5t/lwf/shared/adaml21e-4-vs-adamw0.05/probe/hw}{1.4}
\pndef{e13d/cifar100-5t/lwf/shared/adaml21e-4-vs-adamw0.05/probe/n}{5}
\pndef{e13d/cifar100-5t/lwf/shared/adaml21e-4-vs-adamw0.05/probe/p}{0.186}
\pndef{e13d/cifar100-5t/lwf/shared/adaml21e-4-vs-adamw0.05/probe/wins}{1/5}
\pndef{e13d/cifar100-5t/lwf/shared/adaml21e-4-vs-sgd1e-4/acc/ci}{[$-$1.2, $+$1.7]}
\pndef{e13d/cifar100-5t/lwf/shared/adaml21e-4-vs-sgd1e-4/acc/diff}{$+$0.3}
\pndef{e13d/cifar100-5t/lwf/shared/adaml21e-4-vs-sgd1e-4/acc/hw}{1.5}
\pndef{e13d/cifar100-5t/lwf/shared/adaml21e-4-vs-sgd1e-4/acc/n}{5}
\pndef{e13d/cifar100-5t/lwf/shared/adaml21e-4-vs-sgd1e-4/acc/p}{0.657}
\pndef{e13d/cifar100-5t/lwf/shared/adaml21e-4-vs-sgd1e-4/acc/wins}{3/5}
\pndef{e13d/cifar100-5t/lwf/shared/adaml21e-4-vs-sgd1e-4/probe/ci}{[$+$4.0, $+$7.4]}
\pndef{e13d/cifar100-5t/lwf/shared/adaml21e-4-vs-sgd1e-4/probe/diff}{$+$5.7}
\pndef{e13d/cifar100-5t/lwf/shared/adaml21e-4-vs-sgd1e-4/probe/hw}{1.7}
\pndef{e13d/cifar100-5t/lwf/shared/adaml21e-4-vs-sgd1e-4/probe/n}{5}
\pndef{e13d/cifar100-5t/lwf/shared/adaml21e-4-vs-sgd1e-4/probe/p}{$<$0.001}
\pndef{e13d/cifar100-5t/lwf/shared/adaml21e-4-vs-sgd1e-4/probe/wins}{5/5}
\pndef{e13d/cifar100-5t/lwf/shared/adaml25e-4-vs-adam0/acc/ci}{[$-$8.4, $-$4.9]}
\pndef{e13d/cifar100-5t/lwf/shared/adaml25e-4-vs-adam0/acc/diff}{$-$6.7}
\pndef{e13d/cifar100-5t/lwf/shared/adaml25e-4-vs-adam0/acc/hw}{1.7}
\pndef{e13d/cifar100-5t/lwf/shared/adaml25e-4-vs-adam0/acc/n}{5}
\pndef{e13d/cifar100-5t/lwf/shared/adaml25e-4-vs-adam0/acc/p}{$<$0.001}
\pndef{e13d/cifar100-5t/lwf/shared/adaml25e-4-vs-adam0/acc/wins}{0/5}
\pndef{e13d/cifar100-5t/lwf/shared/adaml25e-4-vs-adam0/probe/ci}{[$-$2.0, $-$1.1]}
\pndef{e13d/cifar100-5t/lwf/shared/adaml25e-4-vs-adam0/probe/diff}{$-$1.5}
\pndef{e13d/cifar100-5t/lwf/shared/adaml25e-4-vs-adam0/probe/hw}{0.4}
\pndef{e13d/cifar100-5t/lwf/shared/adaml25e-4-vs-adam0/probe/n}{5}
\pndef{e13d/cifar100-5t/lwf/shared/adaml25e-4-vs-adam0/probe/p}{$<$0.001}
\pndef{e13d/cifar100-5t/lwf/shared/adaml25e-4-vs-adam0/probe/wins}{0/5}
\pndef{e13d/cifar100-5t/lwf/shared/adaml25e-4-vs-adaml21e-4/acc/ci}{[$-$5.3, $-$2.5]}
\pndef{e13d/cifar100-5t/lwf/shared/adaml25e-4-vs-adaml21e-4/acc/diff}{$-$3.9}
\pndef{e13d/cifar100-5t/lwf/shared/adaml25e-4-vs-adaml21e-4/acc/hw}{1.4}
\pndef{e13d/cifar100-5t/lwf/shared/adaml25e-4-vs-adaml21e-4/acc/n}{5}
\pndef{e13d/cifar100-5t/lwf/shared/adaml25e-4-vs-adaml21e-4/acc/p}{0.001}
\pndef{e13d/cifar100-5t/lwf/shared/adaml25e-4-vs-adaml21e-4/acc/wins}{0/5}
\pndef{e13d/cifar100-5t/lwf/shared/adaml25e-4-vs-adaml21e-4/probe/ci}{[$-$1.9, $+$0.5]}
\pndef{e13d/cifar100-5t/lwf/shared/adaml25e-4-vs-adaml21e-4/probe/diff}{$-$0.7}
\pndef{e13d/cifar100-5t/lwf/shared/adaml25e-4-vs-adaml21e-4/probe/hw}{1.2}
\pndef{e13d/cifar100-5t/lwf/shared/adaml25e-4-vs-adaml21e-4/probe/n}{5}
\pndef{e13d/cifar100-5t/lwf/shared/adaml25e-4-vs-adaml21e-4/probe/p}{0.168}
\pndef{e13d/cifar100-5t/lwf/shared/adaml25e-4-vs-adaml21e-4/probe/wins}{2/5}
\pndef{e13d/cifar100-5t/lwf/shared/adaml25e-4-vs-adamw0.05/acc/ci}{[$-$8.0, $-$4.7]}
\pndef{e13d/cifar100-5t/lwf/shared/adaml25e-4-vs-adamw0.05/acc/diff}{$-$6.3}
\pndef{e13d/cifar100-5t/lwf/shared/adaml25e-4-vs-adamw0.05/acc/hw}{1.6}
\pndef{e13d/cifar100-5t/lwf/shared/adaml25e-4-vs-adamw0.05/acc/n}{5}
\pndef{e13d/cifar100-5t/lwf/shared/adaml25e-4-vs-adamw0.05/acc/p}{$<$0.001}
\pndef{e13d/cifar100-5t/lwf/shared/adaml25e-4-vs-adamw0.05/acc/wins}{0/5}
\pndef{e13d/cifar100-5t/lwf/shared/adaml25e-4-vs-adamw0.05/probe/ci}{[$-$2.1, $-$1.0]}
\pndef{e13d/cifar100-5t/lwf/shared/adaml25e-4-vs-adamw0.05/probe/diff}{$-$1.5}
\pndef{e13d/cifar100-5t/lwf/shared/adaml25e-4-vs-adamw0.05/probe/hw}{0.5}
\pndef{e13d/cifar100-5t/lwf/shared/adaml25e-4-vs-adamw0.05/probe/n}{5}
\pndef{e13d/cifar100-5t/lwf/shared/adaml25e-4-vs-adamw0.05/probe/p}{0.001}
\pndef{e13d/cifar100-5t/lwf/shared/adaml25e-4-vs-adamw0.05/probe/wins}{0/5}
\pndef{e13d/cifar100-5t/lwf/shared/adaml25e-4-vs-sgd1e-4/acc/ci}{[$-$5.5, $-$1.8]}
\pndef{e13d/cifar100-5t/lwf/shared/adaml25e-4-vs-sgd1e-4/acc/diff}{$-$3.7}
\pndef{e13d/cifar100-5t/lwf/shared/adaml25e-4-vs-sgd1e-4/acc/hw}{1.9}
\pndef{e13d/cifar100-5t/lwf/shared/adaml25e-4-vs-sgd1e-4/acc/n}{5}
\pndef{e13d/cifar100-5t/lwf/shared/adaml25e-4-vs-sgd1e-4/acc/p}{0.005}
\pndef{e13d/cifar100-5t/lwf/shared/adaml25e-4-vs-sgd1e-4/acc/wins}{0/5}
\pndef{e13d/cifar100-5t/lwf/shared/adaml25e-4-vs-sgd1e-4/probe/ci}{[$+$4.2, $+$5.8]}
\pndef{e13d/cifar100-5t/lwf/shared/adaml25e-4-vs-sgd1e-4/probe/diff}{$+$5.0}
\pndef{e13d/cifar100-5t/lwf/shared/adaml25e-4-vs-sgd1e-4/probe/hw}{0.8}
\pndef{e13d/cifar100-5t/lwf/shared/adaml25e-4-vs-sgd1e-4/probe/n}{5}
\pndef{e13d/cifar100-5t/lwf/shared/adaml25e-4-vs-sgd1e-4/probe/p}{$<$0.001}
\pndef{e13d/cifar100-5t/lwf/shared/adaml25e-4-vs-sgd1e-4/probe/wins}{5/5}
\pndef{e13d/cifar100-5t/lwf/shared/adamw0.05-vs-adam0/acc/ci}{[$-$0.5, $-$0.2]}
\pndef{e13d/cifar100-5t/lwf/shared/adamw0.05-vs-adam0/acc/diff}{$-$0.3}
\pndef{e13d/cifar100-5t/lwf/shared/adamw0.05-vs-adam0/acc/hw}{0.1}
\pndef{e13d/cifar100-5t/lwf/shared/adamw0.05-vs-adam0/acc/n}{5}
\pndef{e13d/cifar100-5t/lwf/shared/adamw0.05-vs-adam0/acc/p}{0.002}
\pndef{e13d/cifar100-5t/lwf/shared/adamw0.05-vs-adam0/acc/wins}{0/5}
\pndef{e13d/cifar100-5t/lwf/shared/adamw0.05-vs-adam0/probe/ci}{[$-$0.5, $+$0.5]}
\pndef{e13d/cifar100-5t/lwf/shared/adamw0.05-vs-adam0/probe/diff}{0.0}
\pndef{e13d/cifar100-5t/lwf/shared/adamw0.05-vs-adam0/probe/hw}{0.5}
\pndef{e13d/cifar100-5t/lwf/shared/adamw0.05-vs-adam0/probe/n}{5}
\pndef{e13d/cifar100-5t/lwf/shared/adamw0.05-vs-adam0/probe/p}{1.000}
\pndef{e13d/cifar100-5t/lwf/shared/adamw0.05-vs-adam0/probe/wins}{2/5}
\pndef{e13d/cifar100-5t/lwf/shared/adamw0.05-vs-adaml21e-4/acc/ci}{[$+$1.5, $+$3.3]}
\pndef{e13d/cifar100-5t/lwf/shared/adamw0.05-vs-adaml21e-4/acc/diff}{$+$2.4}
\pndef{e13d/cifar100-5t/lwf/shared/adamw0.05-vs-adaml21e-4/acc/hw}{0.9}
\pndef{e13d/cifar100-5t/lwf/shared/adamw0.05-vs-adaml21e-4/acc/n}{5}
\pndef{e13d/cifar100-5t/lwf/shared/adamw0.05-vs-adaml21e-4/acc/p}{0.002}
\pndef{e13d/cifar100-5t/lwf/shared/adamw0.05-vs-adaml21e-4/acc/wins}{5/5}
\pndef{e13d/cifar100-5t/lwf/shared/adamw0.05-vs-adaml21e-4/probe/ci}{[$-$0.6, $+$2.2]}
\pndef{e13d/cifar100-5t/lwf/shared/adamw0.05-vs-adaml21e-4/probe/diff}{$+$0.8}
\pndef{e13d/cifar100-5t/lwf/shared/adamw0.05-vs-adaml21e-4/probe/hw}{1.4}
\pndef{e13d/cifar100-5t/lwf/shared/adamw0.05-vs-adaml21e-4/probe/n}{5}
\pndef{e13d/cifar100-5t/lwf/shared/adamw0.05-vs-adaml21e-4/probe/p}{0.186}
\pndef{e13d/cifar100-5t/lwf/shared/adamw0.05-vs-adaml21e-4/probe/wins}{4/5}
\pndef{e13d/cifar100-5t/lwf/shared/adamw0.05-vs-adaml25e-4/acc/ci}{[$+$4.7, $+$8.0]}
\pndef{e13d/cifar100-5t/lwf/shared/adamw0.05-vs-adaml25e-4/acc/diff}{$+$6.3}
\pndef{e13d/cifar100-5t/lwf/shared/adamw0.05-vs-adaml25e-4/acc/hw}{1.6}
\pndef{e13d/cifar100-5t/lwf/shared/adamw0.05-vs-adaml25e-4/acc/n}{5}
\pndef{e13d/cifar100-5t/lwf/shared/adamw0.05-vs-adaml25e-4/acc/p}{$<$0.001}
\pndef{e13d/cifar100-5t/lwf/shared/adamw0.05-vs-adaml25e-4/acc/wins}{5/5}
\pndef{e13d/cifar100-5t/lwf/shared/adamw0.05-vs-adaml25e-4/probe/ci}{[$+$1.0, $+$2.1]}
\pndef{e13d/cifar100-5t/lwf/shared/adamw0.05-vs-adaml25e-4/probe/diff}{$+$1.5}
\pndef{e13d/cifar100-5t/lwf/shared/adamw0.05-vs-adaml25e-4/probe/hw}{0.5}
\pndef{e13d/cifar100-5t/lwf/shared/adamw0.05-vs-adaml25e-4/probe/n}{5}
\pndef{e13d/cifar100-5t/lwf/shared/adamw0.05-vs-adaml25e-4/probe/p}{0.001}
\pndef{e13d/cifar100-5t/lwf/shared/adamw0.05-vs-adaml25e-4/probe/wins}{5/5}
\pndef{e13d/cifar100-5t/lwf/shared/adamw0.05-vs-sgd1e-4/acc/ci}{[$+$1.8, $+$3.6]}
\pndef{e13d/cifar100-5t/lwf/shared/adamw0.05-vs-sgd1e-4/acc/diff}{$+$2.7}
\pndef{e13d/cifar100-5t/lwf/shared/adamw0.05-vs-sgd1e-4/acc/hw}{0.9}
\pndef{e13d/cifar100-5t/lwf/shared/adamw0.05-vs-sgd1e-4/acc/n}{5}
\pndef{e13d/cifar100-5t/lwf/shared/adamw0.05-vs-sgd1e-4/acc/p}{0.001}
\pndef{e13d/cifar100-5t/lwf/shared/adamw0.05-vs-sgd1e-4/acc/wins}{5/5}
\pndef{e13d/cifar100-5t/lwf/shared/adamw0.05-vs-sgd1e-4/probe/ci}{[$+$5.9, $+$7.1]}
\pndef{e13d/cifar100-5t/lwf/shared/adamw0.05-vs-sgd1e-4/probe/diff}{$+$6.5}
\pndef{e13d/cifar100-5t/lwf/shared/adamw0.05-vs-sgd1e-4/probe/hw}{0.6}
\pndef{e13d/cifar100-5t/lwf/shared/adamw0.05-vs-sgd1e-4/probe/n}{5}
\pndef{e13d/cifar100-5t/lwf/shared/adamw0.05-vs-sgd1e-4/probe/p}{$<$0.001}
\pndef{e13d/cifar100-5t/lwf/shared/adamw0.05-vs-sgd1e-4/probe/wins}{5/5}
\pndef{e13d/cifar100-5t/uniform/shared/adaml21e-4-vs-adam0/acc/ci}{[$-$13.6, $-$3.5]}
\pndef{e13d/cifar100-5t/uniform/shared/adaml21e-4-vs-adam0/acc/diff}{$-$8.5}
\pndef{e13d/cifar100-5t/uniform/shared/adaml21e-4-vs-adam0/acc/hw}{5.1}
\pndef{e13d/cifar100-5t/uniform/shared/adaml21e-4-vs-adam0/acc/n}{5}
\pndef{e13d/cifar100-5t/uniform/shared/adaml21e-4-vs-adam0/acc/p}{0.010}
\pndef{e13d/cifar100-5t/uniform/shared/adaml21e-4-vs-adam0/acc/wins}{0/5}
\pndef{e13d/cifar100-5t/uniform/shared/adaml21e-4-vs-adam0/probe/ci}{[$-$2.8, $-$0.3]}
\pndef{e13d/cifar100-5t/uniform/shared/adaml21e-4-vs-adam0/probe/diff}{$-$1.5}
\pndef{e13d/cifar100-5t/uniform/shared/adaml21e-4-vs-adam0/probe/hw}{1.3}
\pndef{e13d/cifar100-5t/uniform/shared/adaml21e-4-vs-adam0/probe/n}{5}
\pndef{e13d/cifar100-5t/uniform/shared/adaml21e-4-vs-adam0/probe/p}{0.028}
\pndef{e13d/cifar100-5t/uniform/shared/adaml21e-4-vs-adam0/probe/wins}{1/5}
\pndef{e13d/cifar100-5t/uniform/shared/adaml21e-4-vs-adaml25e-4/acc/ci}{[$-$7.6, $+$1.7]}
\pndef{e13d/cifar100-5t/uniform/shared/adaml21e-4-vs-adaml25e-4/acc/diff}{$-$2.9}
\pndef{e13d/cifar100-5t/uniform/shared/adaml21e-4-vs-adaml25e-4/acc/hw}{4.6}
\pndef{e13d/cifar100-5t/uniform/shared/adaml21e-4-vs-adaml25e-4/acc/n}{5}
\pndef{e13d/cifar100-5t/uniform/shared/adaml21e-4-vs-adaml25e-4/acc/p}{0.157}
\pndef{e13d/cifar100-5t/uniform/shared/adaml21e-4-vs-adaml25e-4/acc/wins}{1/5}
\pndef{e13d/cifar100-5t/uniform/shared/adaml21e-4-vs-adaml25e-4/probe/ci}{[$+$5.9, $+$8.3]}
\pndef{e13d/cifar100-5t/uniform/shared/adaml21e-4-vs-adaml25e-4/probe/diff}{$+$7.1}
\pndef{e13d/cifar100-5t/uniform/shared/adaml21e-4-vs-adaml25e-4/probe/hw}{1.2}
\pndef{e13d/cifar100-5t/uniform/shared/adaml21e-4-vs-adaml25e-4/probe/n}{5}
\pndef{e13d/cifar100-5t/uniform/shared/adaml21e-4-vs-adaml25e-4/probe/p}{$<$0.001}
\pndef{e13d/cifar100-5t/uniform/shared/adaml21e-4-vs-adaml25e-4/probe/wins}{5/5}
\pndef{e13d/cifar100-5t/uniform/shared/adaml21e-4-vs-adamw0.05/acc/ci}{[$-$14.5, $-$5.8]}
\pndef{e13d/cifar100-5t/uniform/shared/adaml21e-4-vs-adamw0.05/acc/diff}{$-$10.2}
\pndef{e13d/cifar100-5t/uniform/shared/adaml21e-4-vs-adamw0.05/acc/hw}{4.3}
\pndef{e13d/cifar100-5t/uniform/shared/adaml21e-4-vs-adamw0.05/acc/n}{5}
\pndef{e13d/cifar100-5t/uniform/shared/adaml21e-4-vs-adamw0.05/acc/p}{0.003}
\pndef{e13d/cifar100-5t/uniform/shared/adaml21e-4-vs-adamw0.05/acc/wins}{0/5}
\pndef{e13d/cifar100-5t/uniform/shared/adaml21e-4-vs-adamw0.05/probe/ci}{[$-$3.1, $-$0.1]}
\pndef{e13d/cifar100-5t/uniform/shared/adaml21e-4-vs-adamw0.05/probe/diff}{$-$1.6}
\pndef{e13d/cifar100-5t/uniform/shared/adaml21e-4-vs-adamw0.05/probe/hw}{1.5}
\pndef{e13d/cifar100-5t/uniform/shared/adaml21e-4-vs-adamw0.05/probe/n}{5}
\pndef{e13d/cifar100-5t/uniform/shared/adaml21e-4-vs-adamw0.05/probe/p}{0.043}
\pndef{e13d/cifar100-5t/uniform/shared/adaml21e-4-vs-adamw0.05/probe/wins}{1/5}
\pndef{e13d/cifar100-5t/uniform/shared/adaml21e-4-vs-sgd1e-4/acc/ci}{[$-$24.2, $-$14.9]}
\pndef{e13d/cifar100-5t/uniform/shared/adaml21e-4-vs-sgd1e-4/acc/diff}{$-$19.6}
\pndef{e13d/cifar100-5t/uniform/shared/adaml21e-4-vs-sgd1e-4/acc/hw}{4.6}
\pndef{e13d/cifar100-5t/uniform/shared/adaml21e-4-vs-sgd1e-4/acc/n}{5}
\pndef{e13d/cifar100-5t/uniform/shared/adaml21e-4-vs-sgd1e-4/acc/p}{$<$0.001}
\pndef{e13d/cifar100-5t/uniform/shared/adaml21e-4-vs-sgd1e-4/acc/wins}{0/5}
\pndef{e13d/cifar100-5t/uniform/shared/adaml21e-4-vs-sgd1e-4/probe/ci}{[$+$0.3, $+$4.1]}
\pndef{e13d/cifar100-5t/uniform/shared/adaml21e-4-vs-sgd1e-4/probe/diff}{$+$2.2}
\pndef{e13d/cifar100-5t/uniform/shared/adaml21e-4-vs-sgd1e-4/probe/hw}{1.9}
\pndef{e13d/cifar100-5t/uniform/shared/adaml21e-4-vs-sgd1e-4/probe/n}{5}
\pndef{e13d/cifar100-5t/uniform/shared/adaml21e-4-vs-sgd1e-4/probe/p}{0.033}
\pndef{e13d/cifar100-5t/uniform/shared/adaml21e-4-vs-sgd1e-4/probe/wins}{4/5}
\pndef{e13d/cifar100-5t/uniform/shared/adaml25e-4-vs-adam0/acc/ci}{[$-$7.9, $-$3.4]}
\pndef{e13d/cifar100-5t/uniform/shared/adaml25e-4-vs-adam0/acc/diff}{$-$5.6}
\pndef{e13d/cifar100-5t/uniform/shared/adaml25e-4-vs-adam0/acc/hw}{2.3}
\pndef{e13d/cifar100-5t/uniform/shared/adaml25e-4-vs-adam0/acc/n}{5}
\pndef{e13d/cifar100-5t/uniform/shared/adaml25e-4-vs-adam0/acc/p}{0.002}
\pndef{e13d/cifar100-5t/uniform/shared/adaml25e-4-vs-adam0/acc/wins}{0/5}
\pndef{e13d/cifar100-5t/uniform/shared/adaml25e-4-vs-adam0/probe/ci}{[$-$9.9, $-$7.4]}
\pndef{e13d/cifar100-5t/uniform/shared/adaml25e-4-vs-adam0/probe/diff}{$-$8.6}
\pndef{e13d/cifar100-5t/uniform/shared/adaml25e-4-vs-adam0/probe/hw}{1.2}
\pndef{e13d/cifar100-5t/uniform/shared/adaml25e-4-vs-adam0/probe/n}{5}
\pndef{e13d/cifar100-5t/uniform/shared/adaml25e-4-vs-adam0/probe/p}{$<$0.001}
\pndef{e13d/cifar100-5t/uniform/shared/adaml25e-4-vs-adam0/probe/wins}{0/5}
\pndef{e13d/cifar100-5t/uniform/shared/adaml25e-4-vs-adaml21e-4/acc/ci}{[$-$1.7, $+$7.6]}
\pndef{e13d/cifar100-5t/uniform/shared/adaml25e-4-vs-adaml21e-4/acc/diff}{$+$2.9}
\pndef{e13d/cifar100-5t/uniform/shared/adaml25e-4-vs-adaml21e-4/acc/hw}{4.6}
\pndef{e13d/cifar100-5t/uniform/shared/adaml25e-4-vs-adaml21e-4/acc/n}{5}
\pndef{e13d/cifar100-5t/uniform/shared/adaml25e-4-vs-adaml21e-4/acc/p}{0.157}
\pndef{e13d/cifar100-5t/uniform/shared/adaml25e-4-vs-adaml21e-4/acc/wins}{4/5}
\pndef{e13d/cifar100-5t/uniform/shared/adaml25e-4-vs-adaml21e-4/probe/ci}{[$-$8.3, $-$5.9]}
\pndef{e13d/cifar100-5t/uniform/shared/adaml25e-4-vs-adaml21e-4/probe/diff}{$-$7.1}
\pndef{e13d/cifar100-5t/uniform/shared/adaml25e-4-vs-adaml21e-4/probe/hw}{1.2}
\pndef{e13d/cifar100-5t/uniform/shared/adaml25e-4-vs-adaml21e-4/probe/n}{5}
\pndef{e13d/cifar100-5t/uniform/shared/adaml25e-4-vs-adaml21e-4/probe/p}{$<$0.001}
\pndef{e13d/cifar100-5t/uniform/shared/adaml25e-4-vs-adaml21e-4/probe/wins}{0/5}
\pndef{e13d/cifar100-5t/uniform/shared/adaml25e-4-vs-adamw0.05/acc/ci}{[$-$9.5, $-$5.0]}
\pndef{e13d/cifar100-5t/uniform/shared/adaml25e-4-vs-adamw0.05/acc/diff}{$-$7.2}
\pndef{e13d/cifar100-5t/uniform/shared/adaml25e-4-vs-adamw0.05/acc/hw}{2.2}
\pndef{e13d/cifar100-5t/uniform/shared/adaml25e-4-vs-adamw0.05/acc/n}{5}
\pndef{e13d/cifar100-5t/uniform/shared/adaml25e-4-vs-adamw0.05/acc/p}{$<$0.001}
\pndef{e13d/cifar100-5t/uniform/shared/adaml25e-4-vs-adamw0.05/acc/wins}{0/5}
\pndef{e13d/cifar100-5t/uniform/shared/adaml25e-4-vs-adamw0.05/probe/ci}{[$-$9.6, $-$7.8]}
\pndef{e13d/cifar100-5t/uniform/shared/adaml25e-4-vs-adamw0.05/probe/diff}{$-$8.7}
\pndef{e13d/cifar100-5t/uniform/shared/adaml25e-4-vs-adamw0.05/probe/hw}{0.9}
\pndef{e13d/cifar100-5t/uniform/shared/adaml25e-4-vs-adamw0.05/probe/n}{5}
\pndef{e13d/cifar100-5t/uniform/shared/adaml25e-4-vs-adamw0.05/probe/p}{$<$0.001}
\pndef{e13d/cifar100-5t/uniform/shared/adaml25e-4-vs-adamw0.05/probe/wins}{0/5}
\pndef{e13d/cifar100-5t/uniform/shared/adaml25e-4-vs-sgd1e-4/acc/ci}{[$-$20.5, $-$12.8]}
\pndef{e13d/cifar100-5t/uniform/shared/adaml25e-4-vs-sgd1e-4/acc/diff}{$-$16.7}
\pndef{e13d/cifar100-5t/uniform/shared/adaml25e-4-vs-sgd1e-4/acc/hw}{3.9}
\pndef{e13d/cifar100-5t/uniform/shared/adaml25e-4-vs-sgd1e-4/acc/n}{5}
\pndef{e13d/cifar100-5t/uniform/shared/adaml25e-4-vs-sgd1e-4/acc/p}{$<$0.001}
\pndef{e13d/cifar100-5t/uniform/shared/adaml25e-4-vs-sgd1e-4/acc/wins}{0/5}
\pndef{e13d/cifar100-5t/uniform/shared/adaml25e-4-vs-sgd1e-4/probe/ci}{[$-$6.2, $-$3.6]}
\pndef{e13d/cifar100-5t/uniform/shared/adaml25e-4-vs-sgd1e-4/probe/diff}{$-$4.9}
\pndef{e13d/cifar100-5t/uniform/shared/adaml25e-4-vs-sgd1e-4/probe/hw}{1.3}
\pndef{e13d/cifar100-5t/uniform/shared/adaml25e-4-vs-sgd1e-4/probe/n}{5}
\pndef{e13d/cifar100-5t/uniform/shared/adaml25e-4-vs-sgd1e-4/probe/p}{$<$0.001}
\pndef{e13d/cifar100-5t/uniform/shared/adaml25e-4-vs-sgd1e-4/probe/wins}{0/5}
\pndef{e13d/cifar100-5t/uniform/shared/adamw0.05-vs-adam0/acc/ci}{[$-$1.7, $+$5.0]}
\pndef{e13d/cifar100-5t/uniform/shared/adamw0.05-vs-adam0/acc/diff}{$+$1.6}
\pndef{e13d/cifar100-5t/uniform/shared/adamw0.05-vs-adam0/acc/hw}{3.4}
\pndef{e13d/cifar100-5t/uniform/shared/adamw0.05-vs-adam0/acc/n}{5}
\pndef{e13d/cifar100-5t/uniform/shared/adamw0.05-vs-adam0/acc/p}{0.252}
\pndef{e13d/cifar100-5t/uniform/shared/adamw0.05-vs-adam0/acc/wins}{4/5}
\pndef{e13d/cifar100-5t/uniform/shared/adamw0.05-vs-adam0/probe/ci}{[$-$0.5, $+$0.6]}
\pndef{e13d/cifar100-5t/uniform/shared/adamw0.05-vs-adam0/probe/diff}{0.0}
\pndef{e13d/cifar100-5t/uniform/shared/adamw0.05-vs-adam0/probe/hw}{0.6}
\pndef{e13d/cifar100-5t/uniform/shared/adamw0.05-vs-adam0/probe/n}{5}
\pndef{e13d/cifar100-5t/uniform/shared/adamw0.05-vs-adam0/probe/p}{0.860}
\pndef{e13d/cifar100-5t/uniform/shared/adamw0.05-vs-adam0/probe/wins}{3/5}
\pndef{e13d/cifar100-5t/uniform/shared/adamw0.05-vs-adaml21e-4/acc/ci}{[$+$5.8, $+$14.5]}
\pndef{e13d/cifar100-5t/uniform/shared/adamw0.05-vs-adaml21e-4/acc/diff}{$+$10.2}
\pndef{e13d/cifar100-5t/uniform/shared/adamw0.05-vs-adaml21e-4/acc/hw}{4.3}
\pndef{e13d/cifar100-5t/uniform/shared/adamw0.05-vs-adaml21e-4/acc/n}{5}
\pndef{e13d/cifar100-5t/uniform/shared/adamw0.05-vs-adaml21e-4/acc/p}{0.003}
\pndef{e13d/cifar100-5t/uniform/shared/adamw0.05-vs-adaml21e-4/acc/wins}{5/5}
\pndef{e13d/cifar100-5t/uniform/shared/adamw0.05-vs-adaml21e-4/probe/ci}{[$+$0.1, $+$3.1]}
\pndef{e13d/cifar100-5t/uniform/shared/adamw0.05-vs-adaml21e-4/probe/diff}{$+$1.6}
\pndef{e13d/cifar100-5t/uniform/shared/adamw0.05-vs-adaml21e-4/probe/hw}{1.5}
\pndef{e13d/cifar100-5t/uniform/shared/adamw0.05-vs-adaml21e-4/probe/n}{5}
\pndef{e13d/cifar100-5t/uniform/shared/adamw0.05-vs-adaml21e-4/probe/p}{0.043}
\pndef{e13d/cifar100-5t/uniform/shared/adamw0.05-vs-adaml21e-4/probe/wins}{4/5}
\pndef{e13d/cifar100-5t/uniform/shared/adamw0.05-vs-adaml25e-4/acc/ci}{[$+$5.0, $+$9.5]}
\pndef{e13d/cifar100-5t/uniform/shared/adamw0.05-vs-adaml25e-4/acc/diff}{$+$7.2}
\pndef{e13d/cifar100-5t/uniform/shared/adamw0.05-vs-adaml25e-4/acc/hw}{2.2}
\pndef{e13d/cifar100-5t/uniform/shared/adamw0.05-vs-adaml25e-4/acc/n}{5}
\pndef{e13d/cifar100-5t/uniform/shared/adamw0.05-vs-adaml25e-4/acc/p}{$<$0.001}
\pndef{e13d/cifar100-5t/uniform/shared/adamw0.05-vs-adaml25e-4/acc/wins}{5/5}
\pndef{e13d/cifar100-5t/uniform/shared/adamw0.05-vs-adaml25e-4/probe/ci}{[$+$7.8, $+$9.6]}
\pndef{e13d/cifar100-5t/uniform/shared/adamw0.05-vs-adaml25e-4/probe/diff}{$+$8.7}
\pndef{e13d/cifar100-5t/uniform/shared/adamw0.05-vs-adaml25e-4/probe/hw}{0.9}
\pndef{e13d/cifar100-5t/uniform/shared/adamw0.05-vs-adaml25e-4/probe/n}{5}
\pndef{e13d/cifar100-5t/uniform/shared/adamw0.05-vs-adaml25e-4/probe/p}{$<$0.001}
\pndef{e13d/cifar100-5t/uniform/shared/adamw0.05-vs-adaml25e-4/probe/wins}{5/5}
\pndef{e13d/cifar100-5t/uniform/shared/adamw0.05-vs-sgd1e-4/acc/ci}{[$-$14.0, $-$4.8]}
\pndef{e13d/cifar100-5t/uniform/shared/adamw0.05-vs-sgd1e-4/acc/diff}{$-$9.4}
\pndef{e13d/cifar100-5t/uniform/shared/adamw0.05-vs-sgd1e-4/acc/hw}{4.6}
\pndef{e13d/cifar100-5t/uniform/shared/adamw0.05-vs-sgd1e-4/acc/n}{5}
\pndef{e13d/cifar100-5t/uniform/shared/adamw0.05-vs-sgd1e-4/acc/p}{0.005}
\pndef{e13d/cifar100-5t/uniform/shared/adamw0.05-vs-sgd1e-4/acc/wins}{0/5}
\pndef{e13d/cifar100-5t/uniform/shared/adamw0.05-vs-sgd1e-4/probe/ci}{[$+$2.8, $+$4.7]}
\pndef{e13d/cifar100-5t/uniform/shared/adamw0.05-vs-sgd1e-4/probe/diff}{$+$3.8}
\pndef{e13d/cifar100-5t/uniform/shared/adamw0.05-vs-sgd1e-4/probe/hw}{0.9}
\pndef{e13d/cifar100-5t/uniform/shared/adamw0.05-vs-sgd1e-4/probe/n}{5}
\pndef{e13d/cifar100-5t/uniform/shared/adamw0.05-vs-sgd1e-4/probe/p}{$<$0.001}
\pndef{e13d/cifar100-5t/uniform/shared/adamw0.05-vs-sgd1e-4/probe/wins}{5/5}
\pndef{e13ewc/adam0/acc}{66.8}
\pndef{e13ewc/adam0/accsd}{0.5}
\pndef{e13ewc/adam0/chosen}{1000}
\pndef{e13ewc/adam0/lam10}{39.0}
\pndef{e13ewc/adam0/lam10/n}{3}
\pndef{e13ewc/adam0/lam100}{64.3}
\pndef{e13ewc/adam0/lam100/n}{5}
\pndef{e13ewc/adam0/lam1000}{66.8}
\pndef{e13ewc/adam0/lam1000/n}{3}
\pndef{e13ewc/adam0/lam1000sd}{0.5}
\pndef{e13ewc/adam0/lam100sd}{0.9}
\pndef{e13ewc/adam0/lam10sd}{2.2}
\pndef{e13ewc/adam0/lam30}{54.3}
\pndef{e13ewc/adam0/lam30/n}{3}
\pndef{e13ewc/adam0/lam30sd}{0.8}
\pndef{e13ewc/adam0/nsel}{3}
\pndef{e13ewc/adaml21e-4-vs-adamw0.05/ci}{[$-$1.6, $+$0.8]}
\pndef{e13ewc/adaml21e-4-vs-adamw0.05/diff}{$-$0.4}
\pndef{e13ewc/adaml21e-4-vs-adamw0.05/hw}{1.2}
\pndef{e13ewc/adaml21e-4-vs-adamw0.05/n}{3}
\pndef{e13ewc/adaml21e-4-vs-adamw0.05/p}{0.273}
\pndef{e13ewc/adaml21e-4-vs-adamw0.05/wins}{0/3}
\pndef{e13ewc/adaml21e-4/acc}{66.8}
\pndef{e13ewc/adaml21e-4/accsd}{0.1}
\pndef{e13ewc/adaml21e-4/chosen}{1000}
\pndef{e13ewc/adaml21e-4/lam10}{37.3}
\pndef{e13ewc/adaml21e-4/lam10/n}{3}
\pndef{e13ewc/adaml21e-4/lam100}{59.4}
\pndef{e13ewc/adaml21e-4/lam100/n}{5}
\pndef{e13ewc/adaml21e-4/lam1000}{66.8}
\pndef{e13ewc/adaml21e-4/lam1000/n}{3}
\pndef{e13ewc/adaml21e-4/lam1000sd}{0.1}
\pndef{e13ewc/adaml21e-4/lam100sd}{1.2}
\pndef{e13ewc/adaml21e-4/lam10sd}{1.4}
\pndef{e13ewc/adaml21e-4/lam30}{48.9}
\pndef{e13ewc/adaml21e-4/lam30/n}{3}
\pndef{e13ewc/adaml21e-4/lam30sd}{1.9}
\pndef{e13ewc/adaml21e-4/nsel}{3}
\pndef{e13ewc/adamw0.05/acc}{67.2}
\pndef{e13ewc/adamw0.05/accsd}{0.4}
\pndef{e13ewc/adamw0.05/chosen}{1000}
\pndef{e13ewc/adamw0.05/lam10}{38.0}
\pndef{e13ewc/adamw0.05/lam10/n}{3}
\pndef{e13ewc/adamw0.05/lam100}{64.8}
\pndef{e13ewc/adamw0.05/lam100/n}{5}
\pndef{e13ewc/adamw0.05/lam1000}{67.2}
\pndef{e13ewc/adamw0.05/lam1000/n}{3}
\pndef{e13ewc/adamw0.05/lam1000sd}{0.4}
\pndef{e13ewc/adamw0.05/lam100sd}{0.4}
\pndef{e13ewc/adamw0.05/lam10sd}{3.4}
\pndef{e13ewc/adamw0.05/lam30}{52.8}
\pndef{e13ewc/adamw0.05/lam30/n}{3}
\pndef{e13ewc/adamw0.05/lam30sd}{2.2}
\pndef{e13ewc/adamw0.05/nsel}{3}
\pndef{e13h/cifar100-10t-cil/der/adam0/shared-vs-shared_reinit/acc/ci}{[$-$0.2, $+$0.4]}
\pndef{e13h/cifar100-10t-cil/der/adam0/shared-vs-shared_reinit/acc/diff}{$+$0.1}
\pndef{e13h/cifar100-10t-cil/der/adam0/shared-vs-shared_reinit/acc/hw}{0.3}
\pndef{e13h/cifar100-10t-cil/der/adam0/shared-vs-shared_reinit/acc/n}{3}
\pndef{e13h/cifar100-10t-cil/der/adam0/shared-vs-shared_reinit/acc/p}{0.459}
\pndef{e13h/cifar100-10t-cil/der/adam0/shared-vs-shared_reinit/acc/wins}{2/3}
\pndef{e13h/cifar100-10t-cil/der/adam0/shared-vs-shared_reinit/probe/ci}{[$-$2.5, $+$2.5]}
\pndef{e13h/cifar100-10t-cil/der/adam0/shared-vs-shared_reinit/probe/diff}{0.0}
\pndef{e13h/cifar100-10t-cil/der/adam0/shared-vs-shared_reinit/probe/hw}{2.5}
\pndef{e13h/cifar100-10t-cil/der/adam0/shared-vs-shared_reinit/probe/n}{3}
\pndef{e13h/cifar100-10t-cil/der/adam0/shared-vs-shared_reinit/probe/p}{0.984}
\pndef{e13h/cifar100-10t-cil/der/adam0/shared-vs-shared_reinit/probe/wins}{1/3}
\pndef{e13h/cifar100-10t-cil/der/adam0/shared_reinit-vs-shared/acc/ci}{[$-$0.4, $+$0.2]}
\pndef{e13h/cifar100-10t-cil/der/adam0/shared_reinit-vs-shared/acc/diff}{$-$0.1}
\pndef{e13h/cifar100-10t-cil/der/adam0/shared_reinit-vs-shared/acc/hw}{0.3}
\pndef{e13h/cifar100-10t-cil/der/adam0/shared_reinit-vs-shared/acc/n}{3}
\pndef{e13h/cifar100-10t-cil/der/adam0/shared_reinit-vs-shared/acc/p}{0.459}
\pndef{e13h/cifar100-10t-cil/der/adam0/shared_reinit-vs-shared/acc/wins}{1/3}
\pndef{e13h/cifar100-10t-cil/der/adam0/shared_reinit-vs-shared/probe/ci}{[$-$2.5, $+$2.5]}
\pndef{e13h/cifar100-10t-cil/der/adam0/shared_reinit-vs-shared/probe/diff}{0.0}
\pndef{e13h/cifar100-10t-cil/der/adam0/shared_reinit-vs-shared/probe/hw}{2.5}
\pndef{e13h/cifar100-10t-cil/der/adam0/shared_reinit-vs-shared/probe/n}{3}
\pndef{e13h/cifar100-10t-cil/der/adam0/shared_reinit-vs-shared/probe/p}{0.984}
\pndef{e13h/cifar100-10t-cil/der/adam0/shared_reinit-vs-shared/probe/wins}{2/3}
\pndef{e13h/cifar100-10t-cil/der/adaml21e-4/shared-vs-shared_reinit/acc/ci}{[$-$2.1, $-$1.2]}
\pndef{e13h/cifar100-10t-cil/der/adaml21e-4/shared-vs-shared_reinit/acc/diff}{$-$1.7}
\pndef{e13h/cifar100-10t-cil/der/adaml21e-4/shared-vs-shared_reinit/acc/hw}{0.4}
\pndef{e13h/cifar100-10t-cil/der/adaml21e-4/shared-vs-shared_reinit/acc/n}{3}
\pndef{e13h/cifar100-10t-cil/der/adaml21e-4/shared-vs-shared_reinit/acc/p}{0.004}
\pndef{e13h/cifar100-10t-cil/der/adaml21e-4/shared-vs-shared_reinit/acc/wins}{0/3}
\pndef{e13h/cifar100-10t-cil/der/adaml21e-4/shared-vs-shared_reinit/probe/ci}{[$-$5.0, $+$0.7]}
\pndef{e13h/cifar100-10t-cil/der/adaml21e-4/shared-vs-shared_reinit/probe/diff}{$-$2.2}
\pndef{e13h/cifar100-10t-cil/der/adaml21e-4/shared-vs-shared_reinit/probe/hw}{2.9}
\pndef{e13h/cifar100-10t-cil/der/adaml21e-4/shared-vs-shared_reinit/probe/n}{3}
\pndef{e13h/cifar100-10t-cil/der/adaml21e-4/shared-vs-shared_reinit/probe/p}{0.083}
\pndef{e13h/cifar100-10t-cil/der/adaml21e-4/shared-vs-shared_reinit/probe/wins}{0/3}
\pndef{e13h/cifar100-10t-cil/der/adaml21e-4/shared_reinit-vs-shared/acc/ci}{[$+$1.2, $+$2.1]}
\pndef{e13h/cifar100-10t-cil/der/adaml21e-4/shared_reinit-vs-shared/acc/diff}{$+$1.7}
\pndef{e13h/cifar100-10t-cil/der/adaml21e-4/shared_reinit-vs-shared/acc/hw}{0.4}
\pndef{e13h/cifar100-10t-cil/der/adaml21e-4/shared_reinit-vs-shared/acc/n}{3}
\pndef{e13h/cifar100-10t-cil/der/adaml21e-4/shared_reinit-vs-shared/acc/p}{0.004}
\pndef{e13h/cifar100-10t-cil/der/adaml21e-4/shared_reinit-vs-shared/acc/wins}{3/3}
\pndef{e13h/cifar100-10t-cil/der/adaml21e-4/shared_reinit-vs-shared/probe/ci}{[$-$0.7, $+$5.0]}
\pndef{e13h/cifar100-10t-cil/der/adaml21e-4/shared_reinit-vs-shared/probe/diff}{$+$2.2}
\pndef{e13h/cifar100-10t-cil/der/adaml21e-4/shared_reinit-vs-shared/probe/hw}{2.9}
\pndef{e13h/cifar100-10t-cil/der/adaml21e-4/shared_reinit-vs-shared/probe/n}{3}
\pndef{e13h/cifar100-10t-cil/der/adaml21e-4/shared_reinit-vs-shared/probe/p}{0.083}
\pndef{e13h/cifar100-10t-cil/der/adaml21e-4/shared_reinit-vs-shared/probe/wins}{3/3}
\pndef{e13h/cifar100-10t-cil/der/adaml25e-4/shared-vs-shared_reinit/acc/ci}{[$-$2.3, $+$0.3]}
\pndef{e13h/cifar100-10t-cil/der/adaml25e-4/shared-vs-shared_reinit/acc/diff}{$-$1.0}
\pndef{e13h/cifar100-10t-cil/der/adaml25e-4/shared-vs-shared_reinit/acc/hw}{1.3}
\pndef{e13h/cifar100-10t-cil/der/adaml25e-4/shared-vs-shared_reinit/acc/n}{3}
\pndef{e13h/cifar100-10t-cil/der/adaml25e-4/shared-vs-shared_reinit/acc/p}{0.076}
\pndef{e13h/cifar100-10t-cil/der/adaml25e-4/shared-vs-shared_reinit/acc/wins}{0/3}
\pndef{e13h/cifar100-10t-cil/der/adaml25e-4/shared-vs-shared_reinit/probe/ci}{[$-$4.8, $+$0.7]}
\pndef{e13h/cifar100-10t-cil/der/adaml25e-4/shared-vs-shared_reinit/probe/diff}{$-$2.1}
\pndef{e13h/cifar100-10t-cil/der/adaml25e-4/shared-vs-shared_reinit/probe/hw}{2.8}
\pndef{e13h/cifar100-10t-cil/der/adaml25e-4/shared-vs-shared_reinit/probe/n}{3}
\pndef{e13h/cifar100-10t-cil/der/adaml25e-4/shared-vs-shared_reinit/probe/p}{0.086}
\pndef{e13h/cifar100-10t-cil/der/adaml25e-4/shared-vs-shared_reinit/probe/wins}{0/3}
\pndef{e13h/cifar100-10t-cil/der/adaml25e-4/shared_reinit-vs-shared/acc/ci}{[$-$0.3, $+$2.3]}
\pndef{e13h/cifar100-10t-cil/der/adaml25e-4/shared_reinit-vs-shared/acc/diff}{$+$1.0}
\pndef{e13h/cifar100-10t-cil/der/adaml25e-4/shared_reinit-vs-shared/acc/hw}{1.3}
\pndef{e13h/cifar100-10t-cil/der/adaml25e-4/shared_reinit-vs-shared/acc/n}{3}
\pndef{e13h/cifar100-10t-cil/der/adaml25e-4/shared_reinit-vs-shared/acc/p}{0.076}
\pndef{e13h/cifar100-10t-cil/der/adaml25e-4/shared_reinit-vs-shared/acc/wins}{3/3}
\pndef{e13h/cifar100-10t-cil/der/adaml25e-4/shared_reinit-vs-shared/probe/ci}{[$-$0.7, $+$4.8]}
\pndef{e13h/cifar100-10t-cil/der/adaml25e-4/shared_reinit-vs-shared/probe/diff}{$+$2.1}
\pndef{e13h/cifar100-10t-cil/der/adaml25e-4/shared_reinit-vs-shared/probe/hw}{2.8}
\pndef{e13h/cifar100-10t-cil/der/adaml25e-4/shared_reinit-vs-shared/probe/n}{3}
\pndef{e13h/cifar100-10t-cil/der/adaml25e-4/shared_reinit-vs-shared/probe/p}{0.086}
\pndef{e13h/cifar100-10t-cil/der/adaml25e-4/shared_reinit-vs-shared/probe/wins}{3/3}
\pndef{e13h/cifar100-10t-cil/der/adamw0.05/shared-vs-shared_reinit/acc/ci}{[$-$0.2, $+$0.4]}
\pndef{e13h/cifar100-10t-cil/der/adamw0.05/shared-vs-shared_reinit/acc/diff}{$+$0.1}
\pndef{e13h/cifar100-10t-cil/der/adamw0.05/shared-vs-shared_reinit/acc/hw}{0.3}
\pndef{e13h/cifar100-10t-cil/der/adamw0.05/shared-vs-shared_reinit/acc/n}{3}
\pndef{e13h/cifar100-10t-cil/der/adamw0.05/shared-vs-shared_reinit/acc/p}{0.317}
\pndef{e13h/cifar100-10t-cil/der/adamw0.05/shared-vs-shared_reinit/acc/wins}{2/3}
\pndef{e13h/cifar100-10t-cil/der/adamw0.05/shared-vs-shared_reinit/probe/ci}{[$-$1.3, $+$1.8]}
\pndef{e13h/cifar100-10t-cil/der/adamw0.05/shared-vs-shared_reinit/probe/diff}{$+$0.3}
\pndef{e13h/cifar100-10t-cil/der/adamw0.05/shared-vs-shared_reinit/probe/hw}{1.6}
\pndef{e13h/cifar100-10t-cil/der/adamw0.05/shared-vs-shared_reinit/probe/n}{3}
\pndef{e13h/cifar100-10t-cil/der/adamw0.05/shared-vs-shared_reinit/probe/p}{0.501}
\pndef{e13h/cifar100-10t-cil/der/adamw0.05/shared-vs-shared_reinit/probe/wins}{2/3}
\pndef{e13h/cifar100-10t-cil/der/adamw0.05/shared_reinit-vs-shared/acc/ci}{[$-$0.4, $+$0.2]}
\pndef{e13h/cifar100-10t-cil/der/adamw0.05/shared_reinit-vs-shared/acc/diff}{$-$0.1}
\pndef{e13h/cifar100-10t-cil/der/adamw0.05/shared_reinit-vs-shared/acc/hw}{0.3}
\pndef{e13h/cifar100-10t-cil/der/adamw0.05/shared_reinit-vs-shared/acc/n}{3}
\pndef{e13h/cifar100-10t-cil/der/adamw0.05/shared_reinit-vs-shared/acc/p}{0.317}
\pndef{e13h/cifar100-10t-cil/der/adamw0.05/shared_reinit-vs-shared/acc/wins}{1/3}
\pndef{e13h/cifar100-10t-cil/der/adamw0.05/shared_reinit-vs-shared/probe/ci}{[$-$1.8, $+$1.3]}
\pndef{e13h/cifar100-10t-cil/der/adamw0.05/shared_reinit-vs-shared/probe/diff}{$-$0.3}
\pndef{e13h/cifar100-10t-cil/der/adamw0.05/shared_reinit-vs-shared/probe/hw}{1.6}
\pndef{e13h/cifar100-10t-cil/der/adamw0.05/shared_reinit-vs-shared/probe/n}{3}
\pndef{e13h/cifar100-10t-cil/der/adamw0.05/shared_reinit-vs-shared/probe/p}{0.501}
\pndef{e13h/cifar100-10t-cil/der/adamw0.05/shared_reinit-vs-shared/probe/wins}{1/3}
\pndef{e13h/cifar100-10t-cil/der/sgd1e-4/shared-vs-shared_reinit/acc/ci}{[$-$0.2, $+$0.2]}
\pndef{e13h/cifar100-10t-cil/der/sgd1e-4/shared-vs-shared_reinit/acc/diff}{0.0}
\pndef{e13h/cifar100-10t-cil/der/sgd1e-4/shared-vs-shared_reinit/acc/hw}{0.2}
\pndef{e13h/cifar100-10t-cil/der/sgd1e-4/shared-vs-shared_reinit/acc/n}{3}
\pndef{e13h/cifar100-10t-cil/der/sgd1e-4/shared-vs-shared_reinit/acc/p}{0.830}
\pndef{e13h/cifar100-10t-cil/der/sgd1e-4/shared-vs-shared_reinit/acc/wins}{2/3}
\pndef{e13h/cifar100-10t-cil/der/sgd1e-4/shared-vs-shared_reinit/probe/ci}{[$-$2.7, $+$3.1]}
\pndef{e13h/cifar100-10t-cil/der/sgd1e-4/shared-vs-shared_reinit/probe/diff}{$+$0.2}
\pndef{e13h/cifar100-10t-cil/der/sgd1e-4/shared-vs-shared_reinit/probe/hw}{2.9}
\pndef{e13h/cifar100-10t-cil/der/sgd1e-4/shared-vs-shared_reinit/probe/n}{3}
\pndef{e13h/cifar100-10t-cil/der/sgd1e-4/shared-vs-shared_reinit/probe/p}{0.821}
\pndef{e13h/cifar100-10t-cil/der/sgd1e-4/shared-vs-shared_reinit/probe/wins}{2/3}
\pndef{e13h/cifar100-10t-cil/der/sgd1e-4/shared_reinit-vs-shared/acc/ci}{[$-$0.2, $+$0.2]}
\pndef{e13h/cifar100-10t-cil/der/sgd1e-4/shared_reinit-vs-shared/acc/diff}{0.0}
\pndef{e13h/cifar100-10t-cil/der/sgd1e-4/shared_reinit-vs-shared/acc/hw}{0.2}
\pndef{e13h/cifar100-10t-cil/der/sgd1e-4/shared_reinit-vs-shared/acc/n}{3}
\pndef{e13h/cifar100-10t-cil/der/sgd1e-4/shared_reinit-vs-shared/acc/p}{0.830}
\pndef{e13h/cifar100-10t-cil/der/sgd1e-4/shared_reinit-vs-shared/acc/wins}{1/3}
\pndef{e13h/cifar100-10t-cil/der/sgd1e-4/shared_reinit-vs-shared/probe/ci}{[$-$3.1, $+$2.7]}
\pndef{e13h/cifar100-10t-cil/der/sgd1e-4/shared_reinit-vs-shared/probe/diff}{$-$0.2}
\pndef{e13h/cifar100-10t-cil/der/sgd1e-4/shared_reinit-vs-shared/probe/hw}{2.9}
\pndef{e13h/cifar100-10t-cil/der/sgd1e-4/shared_reinit-vs-shared/probe/n}{3}
\pndef{e13h/cifar100-10t-cil/der/sgd1e-4/shared_reinit-vs-shared/probe/p}{0.821}
\pndef{e13h/cifar100-10t-cil/der/sgd1e-4/shared_reinit-vs-shared/probe/wins}{1/3}
\pndef{e13h/cifar100-10t-cil/er/adam0/shared-vs-shared_reinit/acc/ci}{[$-$0.8, $+$0.5]}
\pndef{e13h/cifar100-10t-cil/er/adam0/shared-vs-shared_reinit/acc/diff}{$-$0.1}
\pndef{e13h/cifar100-10t-cil/er/adam0/shared-vs-shared_reinit/acc/hw}{0.6}
\pndef{e13h/cifar100-10t-cil/er/adam0/shared-vs-shared_reinit/acc/n}{10}
\pndef{e13h/cifar100-10t-cil/er/adam0/shared-vs-shared_reinit/acc/p}{0.636}
\pndef{e13h/cifar100-10t-cil/er/adam0/shared-vs-shared_reinit/acc/wins}{4/10}
\pndef{e13h/cifar100-10t-cil/er/adam0/shared-vs-shared_reinit/probe/ci}{[$-$0.7, $+$0.7]}
\pndef{e13h/cifar100-10t-cil/er/adam0/shared-vs-shared_reinit/probe/diff}{0.0}
\pndef{e13h/cifar100-10t-cil/er/adam0/shared-vs-shared_reinit/probe/hw}{0.7}
\pndef{e13h/cifar100-10t-cil/er/adam0/shared-vs-shared_reinit/probe/n}{10}
\pndef{e13h/cifar100-10t-cil/er/adam0/shared-vs-shared_reinit/probe/p}{0.941}
\pndef{e13h/cifar100-10t-cil/er/adam0/shared-vs-shared_reinit/probe/wins}{3/10}
\pndef{e13h/cifar100-10t-cil/er/adam0/shared_reinit-vs-shared/acc/ci}{[$-$0.5, $+$0.8]}
\pndef{e13h/cifar100-10t-cil/er/adam0/shared_reinit-vs-shared/acc/diff}{$+$0.1}
\pndef{e13h/cifar100-10t-cil/er/adam0/shared_reinit-vs-shared/acc/hw}{0.6}
\pndef{e13h/cifar100-10t-cil/er/adam0/shared_reinit-vs-shared/acc/n}{10}
\pndef{e13h/cifar100-10t-cil/er/adam0/shared_reinit-vs-shared/acc/p}{0.636}
\pndef{e13h/cifar100-10t-cil/er/adam0/shared_reinit-vs-shared/acc/wins}{6/10}
\pndef{e13h/cifar100-10t-cil/er/adam0/shared_reinit-vs-shared/probe/ci}{[$-$0.7, $+$0.7]}
\pndef{e13h/cifar100-10t-cil/er/adam0/shared_reinit-vs-shared/probe/diff}{0.0}
\pndef{e13h/cifar100-10t-cil/er/adam0/shared_reinit-vs-shared/probe/hw}{0.7}
\pndef{e13h/cifar100-10t-cil/er/adam0/shared_reinit-vs-shared/probe/n}{10}
\pndef{e13h/cifar100-10t-cil/er/adam0/shared_reinit-vs-shared/probe/p}{0.941}
\pndef{e13h/cifar100-10t-cil/er/adam0/shared_reinit-vs-shared/probe/wins}{7/10}
\pndef{e13h/cifar100-10t-cil/er/adaml21e-4/shared-vs-shared_reinit/acc/ci}{[$-$5.8, $-$3.7]}
\pndef{e13h/cifar100-10t-cil/er/adaml21e-4/shared-vs-shared_reinit/acc/diff}{$-$4.7}
\pndef{e13h/cifar100-10t-cil/er/adaml21e-4/shared-vs-shared_reinit/acc/hw}{1.1}
\pndef{e13h/cifar100-10t-cil/er/adaml21e-4/shared-vs-shared_reinit/acc/n}{10}
\pndef{e13h/cifar100-10t-cil/er/adaml21e-4/shared-vs-shared_reinit/acc/p}{$<$0.001}
\pndef{e13h/cifar100-10t-cil/er/adaml21e-4/shared-vs-shared_reinit/acc/wins}{0/10}
\pndef{e13h/cifar100-10t-cil/er/adaml21e-4/shared-vs-shared_reinit/probe/ci}{[$-$2.1, $-$1.1]}
\pndef{e13h/cifar100-10t-cil/er/adaml21e-4/shared-vs-shared_reinit/probe/diff}{$-$1.6}
\pndef{e13h/cifar100-10t-cil/er/adaml21e-4/shared-vs-shared_reinit/probe/hw}{0.5}
\pndef{e13h/cifar100-10t-cil/er/adaml21e-4/shared-vs-shared_reinit/probe/n}{10}
\pndef{e13h/cifar100-10t-cil/er/adaml21e-4/shared-vs-shared_reinit/probe/p}{$<$0.001}
\pndef{e13h/cifar100-10t-cil/er/adaml21e-4/shared-vs-shared_reinit/probe/wins}{0/10}
\pndef{e13h/cifar100-10t-cil/er/adaml21e-4/shared_reinit-vs-shared/acc/ci}{[$+$3.7, $+$5.8]}
\pndef{e13h/cifar100-10t-cil/er/adaml21e-4/shared_reinit-vs-shared/acc/diff}{$+$4.7}
\pndef{e13h/cifar100-10t-cil/er/adaml21e-4/shared_reinit-vs-shared/acc/hw}{1.1}
\pndef{e13h/cifar100-10t-cil/er/adaml21e-4/shared_reinit-vs-shared/acc/n}{10}
\pndef{e13h/cifar100-10t-cil/er/adaml21e-4/shared_reinit-vs-shared/acc/p}{$<$0.001}
\pndef{e13h/cifar100-10t-cil/er/adaml21e-4/shared_reinit-vs-shared/acc/wins}{10/10}
\pndef{e13h/cifar100-10t-cil/er/adaml21e-4/shared_reinit-vs-shared/probe/ci}{[$+$1.1, $+$2.1]}
\pndef{e13h/cifar100-10t-cil/er/adaml21e-4/shared_reinit-vs-shared/probe/diff}{$+$1.6}
\pndef{e13h/cifar100-10t-cil/er/adaml21e-4/shared_reinit-vs-shared/probe/hw}{0.5}
\pndef{e13h/cifar100-10t-cil/er/adaml21e-4/shared_reinit-vs-shared/probe/n}{10}
\pndef{e13h/cifar100-10t-cil/er/adaml21e-4/shared_reinit-vs-shared/probe/p}{$<$0.001}
\pndef{e13h/cifar100-10t-cil/er/adaml21e-4/shared_reinit-vs-shared/probe/wins}{10/10}
\pndef{e13h/cifar100-10t-cil/er/adaml25e-4/shared-vs-shared_reinit/acc/ci}{[$-$6.0, $-$2.2]}
\pndef{e13h/cifar100-10t-cil/er/adaml25e-4/shared-vs-shared_reinit/acc/diff}{$-$4.1}
\pndef{e13h/cifar100-10t-cil/er/adaml25e-4/shared-vs-shared_reinit/acc/hw}{1.9}
\pndef{e13h/cifar100-10t-cil/er/adaml25e-4/shared-vs-shared_reinit/acc/n}{10}
\pndef{e13h/cifar100-10t-cil/er/adaml25e-4/shared-vs-shared_reinit/acc/p}{$<$0.001}
\pndef{e13h/cifar100-10t-cil/er/adaml25e-4/shared-vs-shared_reinit/acc/wins}{0/10}
\pndef{e13h/cifar100-10t-cil/er/adaml25e-4/shared-vs-shared_reinit/probe/ci}{[$-$2.7, $-$1.5]}
\pndef{e13h/cifar100-10t-cil/er/adaml25e-4/shared-vs-shared_reinit/probe/diff}{$-$2.1}
\pndef{e13h/cifar100-10t-cil/er/adaml25e-4/shared-vs-shared_reinit/probe/hw}{0.6}
\pndef{e13h/cifar100-10t-cil/er/adaml25e-4/shared-vs-shared_reinit/probe/n}{10}
\pndef{e13h/cifar100-10t-cil/er/adaml25e-4/shared-vs-shared_reinit/probe/p}{$<$0.001}
\pndef{e13h/cifar100-10t-cil/er/adaml25e-4/shared-vs-shared_reinit/probe/wins}{0/10}
\pndef{e13h/cifar100-10t-cil/er/adaml25e-4/shared_reinit-vs-shared/acc/ci}{[$+$2.2, $+$6.0]}
\pndef{e13h/cifar100-10t-cil/er/adaml25e-4/shared_reinit-vs-shared/acc/diff}{$+$4.1}
\pndef{e13h/cifar100-10t-cil/er/adaml25e-4/shared_reinit-vs-shared/acc/hw}{1.9}
\pndef{e13h/cifar100-10t-cil/er/adaml25e-4/shared_reinit-vs-shared/acc/n}{10}
\pndef{e13h/cifar100-10t-cil/er/adaml25e-4/shared_reinit-vs-shared/acc/p}{$<$0.001}
\pndef{e13h/cifar100-10t-cil/er/adaml25e-4/shared_reinit-vs-shared/acc/wins}{10/10}
\pndef{e13h/cifar100-10t-cil/er/adaml25e-4/shared_reinit-vs-shared/probe/ci}{[$+$1.5, $+$2.7]}
\pndef{e13h/cifar100-10t-cil/er/adaml25e-4/shared_reinit-vs-shared/probe/diff}{$+$2.1}
\pndef{e13h/cifar100-10t-cil/er/adaml25e-4/shared_reinit-vs-shared/probe/hw}{0.6}
\pndef{e13h/cifar100-10t-cil/er/adaml25e-4/shared_reinit-vs-shared/probe/n}{10}
\pndef{e13h/cifar100-10t-cil/er/adaml25e-4/shared_reinit-vs-shared/probe/p}{$<$0.001}
\pndef{e13h/cifar100-10t-cil/er/adaml25e-4/shared_reinit-vs-shared/probe/wins}{10/10}
\pndef{e13h/cifar100-10t-cil/er/adamw0.05/shared-vs-shared_reinit/acc/ci}{[$-$0.8, $+$0.9]}
\pndef{e13h/cifar100-10t-cil/er/adamw0.05/shared-vs-shared_reinit/acc/diff}{0.0}
\pndef{e13h/cifar100-10t-cil/er/adamw0.05/shared-vs-shared_reinit/acc/hw}{0.9}
\pndef{e13h/cifar100-10t-cil/er/adamw0.05/shared-vs-shared_reinit/acc/n}{10}
\pndef{e13h/cifar100-10t-cil/er/adamw0.05/shared-vs-shared_reinit/acc/p}{0.909}
\pndef{e13h/cifar100-10t-cil/er/adamw0.05/shared-vs-shared_reinit/acc/wins}{5/10}
\pndef{e13h/cifar100-10t-cil/er/adamw0.05/shared-vs-shared_reinit/probe/ci}{[$-$0.7, $+$0.1]}
\pndef{e13h/cifar100-10t-cil/er/adamw0.05/shared-vs-shared_reinit/probe/diff}{$-$0.3}
\pndef{e13h/cifar100-10t-cil/er/adamw0.05/shared-vs-shared_reinit/probe/hw}{0.4}
\pndef{e13h/cifar100-10t-cil/er/adamw0.05/shared-vs-shared_reinit/probe/n}{10}
\pndef{e13h/cifar100-10t-cil/er/adamw0.05/shared-vs-shared_reinit/probe/p}{0.151}
\pndef{e13h/cifar100-10t-cil/er/adamw0.05/shared-vs-shared_reinit/probe/wins}{3/10}
\pndef{e13h/cifar100-10t-cil/er/adamw0.05/shared_reinit-vs-shared/acc/ci}{[$-$0.9, $+$0.8]}
\pndef{e13h/cifar100-10t-cil/er/adamw0.05/shared_reinit-vs-shared/acc/diff}{0.0}
\pndef{e13h/cifar100-10t-cil/er/adamw0.05/shared_reinit-vs-shared/acc/hw}{0.9}
\pndef{e13h/cifar100-10t-cil/er/adamw0.05/shared_reinit-vs-shared/acc/n}{10}
\pndef{e13h/cifar100-10t-cil/er/adamw0.05/shared_reinit-vs-shared/acc/p}{0.909}
\pndef{e13h/cifar100-10t-cil/er/adamw0.05/shared_reinit-vs-shared/acc/wins}{5/10}
\pndef{e13h/cifar100-10t-cil/er/adamw0.05/shared_reinit-vs-shared/probe/ci}{[$-$0.1, $+$0.7]}
\pndef{e13h/cifar100-10t-cil/er/adamw0.05/shared_reinit-vs-shared/probe/diff}{$+$0.3}
\pndef{e13h/cifar100-10t-cil/er/adamw0.05/shared_reinit-vs-shared/probe/hw}{0.4}
\pndef{e13h/cifar100-10t-cil/er/adamw0.05/shared_reinit-vs-shared/probe/n}{10}
\pndef{e13h/cifar100-10t-cil/er/adamw0.05/shared_reinit-vs-shared/probe/p}{0.151}
\pndef{e13h/cifar100-10t-cil/er/adamw0.05/shared_reinit-vs-shared/probe/wins}{7/10}
\pndef{e13h/cifar100-10t-cil/er/sgd1e-4/shared-vs-shared_reinit/acc/ci}{[$-$0.5, $+$1.0]}
\pndef{e13h/cifar100-10t-cil/er/sgd1e-4/shared-vs-shared_reinit/acc/diff}{$+$0.3}
\pndef{e13h/cifar100-10t-cil/er/sgd1e-4/shared-vs-shared_reinit/acc/hw}{0.8}
\pndef{e13h/cifar100-10t-cil/er/sgd1e-4/shared-vs-shared_reinit/acc/n}{10}
\pndef{e13h/cifar100-10t-cil/er/sgd1e-4/shared-vs-shared_reinit/acc/p}{0.478}
\pndef{e13h/cifar100-10t-cil/er/sgd1e-4/shared-vs-shared_reinit/acc/wins}{6/10}
\pndef{e13h/cifar100-10t-cil/er/sgd1e-4/shared-vs-shared_reinit/probe/ci}{[$-$0.4, $+$0.9]}
\pndef{e13h/cifar100-10t-cil/er/sgd1e-4/shared-vs-shared_reinit/probe/diff}{$+$0.2}
\pndef{e13h/cifar100-10t-cil/er/sgd1e-4/shared-vs-shared_reinit/probe/hw}{0.6}
\pndef{e13h/cifar100-10t-cil/er/sgd1e-4/shared-vs-shared_reinit/probe/n}{10}
\pndef{e13h/cifar100-10t-cil/er/sgd1e-4/shared-vs-shared_reinit/probe/p}{0.499}
\pndef{e13h/cifar100-10t-cil/er/sgd1e-4/shared-vs-shared_reinit/probe/wins}{6/10}
\pndef{e13h/cifar100-10t-cil/er/sgd1e-4/shared_reinit-vs-shared/acc/ci}{[$-$1.0, $+$0.5]}
\pndef{e13h/cifar100-10t-cil/er/sgd1e-4/shared_reinit-vs-shared/acc/diff}{$-$0.3}
\pndef{e13h/cifar100-10t-cil/er/sgd1e-4/shared_reinit-vs-shared/acc/hw}{0.8}
\pndef{e13h/cifar100-10t-cil/er/sgd1e-4/shared_reinit-vs-shared/acc/n}{10}
\pndef{e13h/cifar100-10t-cil/er/sgd1e-4/shared_reinit-vs-shared/acc/p}{0.478}
\pndef{e13h/cifar100-10t-cil/er/sgd1e-4/shared_reinit-vs-shared/acc/wins}{4/10}
\pndef{e13h/cifar100-10t-cil/er/sgd1e-4/shared_reinit-vs-shared/probe/ci}{[$-$0.9, $+$0.4]}
\pndef{e13h/cifar100-10t-cil/er/sgd1e-4/shared_reinit-vs-shared/probe/diff}{$-$0.2}
\pndef{e13h/cifar100-10t-cil/er/sgd1e-4/shared_reinit-vs-shared/probe/hw}{0.6}
\pndef{e13h/cifar100-10t-cil/er/sgd1e-4/shared_reinit-vs-shared/probe/n}{10}
\pndef{e13h/cifar100-10t-cil/er/sgd1e-4/shared_reinit-vs-shared/probe/p}{0.499}
\pndef{e13h/cifar100-10t-cil/er/sgd1e-4/shared_reinit-vs-shared/probe/wins}{4/10}
\pndef{e13h/cifar100-20t-keep/lwf/adam0/shared-vs-shared_reinit/acc/ci}{[$-$1.8, $+$1.3]}
\pndef{e13h/cifar100-20t-keep/lwf/adam0/shared-vs-shared_reinit/acc/diff}{$-$0.3}
\pndef{e13h/cifar100-20t-keep/lwf/adam0/shared-vs-shared_reinit/acc/hw}{1.6}
\pndef{e13h/cifar100-20t-keep/lwf/adam0/shared-vs-shared_reinit/acc/n}{5}
\pndef{e13h/cifar100-20t-keep/lwf/adam0/shared-vs-shared_reinit/acc/p}{0.675}
\pndef{e13h/cifar100-20t-keep/lwf/adam0/shared-vs-shared_reinit/acc/wins}{2/5}
\pndef{e13h/cifar100-20t-keep/lwf/adam0/shared-vs-shared_reinit/probe/ci}{[$-$0.7, $+$0.4]}
\pndef{e13h/cifar100-20t-keep/lwf/adam0/shared-vs-shared_reinit/probe/diff}{$-$0.2}
\pndef{e13h/cifar100-20t-keep/lwf/adam0/shared-vs-shared_reinit/probe/hw}{0.5}
\pndef{e13h/cifar100-20t-keep/lwf/adam0/shared-vs-shared_reinit/probe/n}{5}
\pndef{e13h/cifar100-20t-keep/lwf/adam0/shared-vs-shared_reinit/probe/p}{0.437}
\pndef{e13h/cifar100-20t-keep/lwf/adam0/shared-vs-shared_reinit/probe/wins}{2/5}
\pndef{e13h/cifar100-20t-keep/lwf/adam0/shared_reinit-vs-shared/acc/ci}{[$-$1.3, $+$1.8]}
\pndef{e13h/cifar100-20t-keep/lwf/adam0/shared_reinit-vs-shared/acc/diff}{$+$0.3}
\pndef{e13h/cifar100-20t-keep/lwf/adam0/shared_reinit-vs-shared/acc/hw}{1.6}
\pndef{e13h/cifar100-20t-keep/lwf/adam0/shared_reinit-vs-shared/acc/n}{5}
\pndef{e13h/cifar100-20t-keep/lwf/adam0/shared_reinit-vs-shared/acc/p}{0.675}
\pndef{e13h/cifar100-20t-keep/lwf/adam0/shared_reinit-vs-shared/acc/wins}{3/5}
\pndef{e13h/cifar100-20t-keep/lwf/adam0/shared_reinit-vs-shared/probe/ci}{[$-$0.4, $+$0.7]}
\pndef{e13h/cifar100-20t-keep/lwf/adam0/shared_reinit-vs-shared/probe/diff}{$+$0.2}
\pndef{e13h/cifar100-20t-keep/lwf/adam0/shared_reinit-vs-shared/probe/hw}{0.5}
\pndef{e13h/cifar100-20t-keep/lwf/adam0/shared_reinit-vs-shared/probe/n}{5}
\pndef{e13h/cifar100-20t-keep/lwf/adam0/shared_reinit-vs-shared/probe/p}{0.437}
\pndef{e13h/cifar100-20t-keep/lwf/adam0/shared_reinit-vs-shared/probe/wins}{3/5}
\pndef{e13h/cifar100-20t-keep/lwf/adaml21e-4/shared-vs-shared_reinit/acc/ci}{[$-$5.7, $+$3.6]}
\pndef{e13h/cifar100-20t-keep/lwf/adaml21e-4/shared-vs-shared_reinit/acc/diff}{$-$1.0}
\pndef{e13h/cifar100-20t-keep/lwf/adaml21e-4/shared-vs-shared_reinit/acc/hw}{4.6}
\pndef{e13h/cifar100-20t-keep/lwf/adaml21e-4/shared-vs-shared_reinit/acc/n}{5}
\pndef{e13h/cifar100-20t-keep/lwf/adaml21e-4/shared-vs-shared_reinit/acc/p}{0.567}
\pndef{e13h/cifar100-20t-keep/lwf/adaml21e-4/shared-vs-shared_reinit/acc/wins}{3/5}
\pndef{e13h/cifar100-20t-keep/lwf/adaml21e-4/shared-vs-shared_reinit/probe/ci}{[$-$1.8, $+$0.7]}
\pndef{e13h/cifar100-20t-keep/lwf/adaml21e-4/shared-vs-shared_reinit/probe/diff}{$-$0.5}
\pndef{e13h/cifar100-20t-keep/lwf/adaml21e-4/shared-vs-shared_reinit/probe/hw}{1.3}
\pndef{e13h/cifar100-20t-keep/lwf/adaml21e-4/shared-vs-shared_reinit/probe/n}{5}
\pndef{e13h/cifar100-20t-keep/lwf/adaml21e-4/shared-vs-shared_reinit/probe/p}{0.314}
\pndef{e13h/cifar100-20t-keep/lwf/adaml21e-4/shared-vs-shared_reinit/probe/wins}{2/5}
\pndef{e13h/cifar100-20t-keep/lwf/adaml21e-4/shared_reinit-vs-shared/acc/ci}{[$-$3.6, $+$5.7]}
\pndef{e13h/cifar100-20t-keep/lwf/adaml21e-4/shared_reinit-vs-shared/acc/diff}{$+$1.0}
\pndef{e13h/cifar100-20t-keep/lwf/adaml21e-4/shared_reinit-vs-shared/acc/hw}{4.6}
\pndef{e13h/cifar100-20t-keep/lwf/adaml21e-4/shared_reinit-vs-shared/acc/n}{5}
\pndef{e13h/cifar100-20t-keep/lwf/adaml21e-4/shared_reinit-vs-shared/acc/p}{0.567}
\pndef{e13h/cifar100-20t-keep/lwf/adaml21e-4/shared_reinit-vs-shared/acc/wins}{2/5}
\pndef{e13h/cifar100-20t-keep/lwf/adaml21e-4/shared_reinit-vs-shared/probe/ci}{[$-$0.7, $+$1.8]}
\pndef{e13h/cifar100-20t-keep/lwf/adaml21e-4/shared_reinit-vs-shared/probe/diff}{$+$0.5}
\pndef{e13h/cifar100-20t-keep/lwf/adaml21e-4/shared_reinit-vs-shared/probe/hw}{1.3}
\pndef{e13h/cifar100-20t-keep/lwf/adaml21e-4/shared_reinit-vs-shared/probe/n}{5}
\pndef{e13h/cifar100-20t-keep/lwf/adaml21e-4/shared_reinit-vs-shared/probe/p}{0.314}
\pndef{e13h/cifar100-20t-keep/lwf/adaml21e-4/shared_reinit-vs-shared/probe/wins}{3/5}
\pndef{e13h/cifar100-20t-keep/lwf/adamw0.05/shared-vs-shared_reinit/acc/ci}{[$-$2.0, $+$1.1]}
\pndef{e13h/cifar100-20t-keep/lwf/adamw0.05/shared-vs-shared_reinit/acc/diff}{$-$0.4}
\pndef{e13h/cifar100-20t-keep/lwf/adamw0.05/shared-vs-shared_reinit/acc/hw}{1.6}
\pndef{e13h/cifar100-20t-keep/lwf/adamw0.05/shared-vs-shared_reinit/acc/n}{5}
\pndef{e13h/cifar100-20t-keep/lwf/adamw0.05/shared-vs-shared_reinit/acc/p}{0.493}
\pndef{e13h/cifar100-20t-keep/lwf/adamw0.05/shared-vs-shared_reinit/acc/wins}{3/5}
\pndef{e13h/cifar100-20t-keep/lwf/adamw0.05/shared-vs-shared_reinit/probe/ci}{[$-$0.8, 0.0]}
\pndef{e13h/cifar100-20t-keep/lwf/adamw0.05/shared-vs-shared_reinit/probe/diff}{$-$0.4}
\pndef{e13h/cifar100-20t-keep/lwf/adamw0.05/shared-vs-shared_reinit/probe/hw}{0.4}
\pndef{e13h/cifar100-20t-keep/lwf/adamw0.05/shared-vs-shared_reinit/probe/n}{5}
\pndef{e13h/cifar100-20t-keep/lwf/adamw0.05/shared-vs-shared_reinit/probe/p}{0.063}
\pndef{e13h/cifar100-20t-keep/lwf/adamw0.05/shared-vs-shared_reinit/probe/wins}{0/5}
\pndef{e13h/cifar100-20t-keep/lwf/adamw0.05/shared_reinit-vs-shared/acc/ci}{[$-$1.1, $+$2.0]}
\pndef{e13h/cifar100-20t-keep/lwf/adamw0.05/shared_reinit-vs-shared/acc/diff}{$+$0.4}
\pndef{e13h/cifar100-20t-keep/lwf/adamw0.05/shared_reinit-vs-shared/acc/hw}{1.6}
\pndef{e13h/cifar100-20t-keep/lwf/adamw0.05/shared_reinit-vs-shared/acc/n}{5}
\pndef{e13h/cifar100-20t-keep/lwf/adamw0.05/shared_reinit-vs-shared/acc/p}{0.493}
\pndef{e13h/cifar100-20t-keep/lwf/adamw0.05/shared_reinit-vs-shared/acc/wins}{2/5}
\pndef{e13h/cifar100-20t-keep/lwf/adamw0.05/shared_reinit-vs-shared/probe/ci}{[0.0, $+$0.8]}
\pndef{e13h/cifar100-20t-keep/lwf/adamw0.05/shared_reinit-vs-shared/probe/diff}{$+$0.4}
\pndef{e13h/cifar100-20t-keep/lwf/adamw0.05/shared_reinit-vs-shared/probe/hw}{0.4}
\pndef{e13h/cifar100-20t-keep/lwf/adamw0.05/shared_reinit-vs-shared/probe/n}{5}
\pndef{e13h/cifar100-20t-keep/lwf/adamw0.05/shared_reinit-vs-shared/probe/p}{0.063}
\pndef{e13h/cifar100-20t-keep/lwf/adamw0.05/shared_reinit-vs-shared/probe/wins}{5/5}
\pndef{e13h/cifar100-20t-keep/uniform/adam0/shared-vs-shared_reinit/acc/ci}{[$-$8.2, $+$0.4]}
\pndef{e13h/cifar100-20t-keep/uniform/adam0/shared-vs-shared_reinit/acc/diff}{$-$3.9}
\pndef{e13h/cifar100-20t-keep/uniform/adam0/shared-vs-shared_reinit/acc/hw}{4.3}
\pndef{e13h/cifar100-20t-keep/uniform/adam0/shared-vs-shared_reinit/acc/n}{5}
\pndef{e13h/cifar100-20t-keep/uniform/adam0/shared-vs-shared_reinit/acc/p}{0.067}
\pndef{e13h/cifar100-20t-keep/uniform/adam0/shared-vs-shared_reinit/acc/wins}{0/5}
\pndef{e13h/cifar100-20t-keep/uniform/adam0/shared-vs-shared_reinit/probe/ci}{[$-$0.4, $+$0.2]}
\pndef{e13h/cifar100-20t-keep/uniform/adam0/shared-vs-shared_reinit/probe/diff}{$-$0.1}
\pndef{e13h/cifar100-20t-keep/uniform/adam0/shared-vs-shared_reinit/probe/hw}{0.3}
\pndef{e13h/cifar100-20t-keep/uniform/adam0/shared-vs-shared_reinit/probe/n}{5}
\pndef{e13h/cifar100-20t-keep/uniform/adam0/shared-vs-shared_reinit/probe/p}{0.484}
\pndef{e13h/cifar100-20t-keep/uniform/adam0/shared-vs-shared_reinit/probe/wins}{2/5}
\pndef{e13h/cifar100-20t-keep/uniform/adam0/shared_reinit-vs-shared/acc/ci}{[$-$0.4, $+$8.2]}
\pndef{e13h/cifar100-20t-keep/uniform/adam0/shared_reinit-vs-shared/acc/diff}{$+$3.9}
\pndef{e13h/cifar100-20t-keep/uniform/adam0/shared_reinit-vs-shared/acc/hw}{4.3}
\pndef{e13h/cifar100-20t-keep/uniform/adam0/shared_reinit-vs-shared/acc/n}{5}
\pndef{e13h/cifar100-20t-keep/uniform/adam0/shared_reinit-vs-shared/acc/p}{0.067}
\pndef{e13h/cifar100-20t-keep/uniform/adam0/shared_reinit-vs-shared/acc/wins}{5/5}
\pndef{e13h/cifar100-20t-keep/uniform/adam0/shared_reinit-vs-shared/probe/ci}{[$-$0.2, $+$0.4]}
\pndef{e13h/cifar100-20t-keep/uniform/adam0/shared_reinit-vs-shared/probe/diff}{$+$0.1}
\pndef{e13h/cifar100-20t-keep/uniform/adam0/shared_reinit-vs-shared/probe/hw}{0.3}
\pndef{e13h/cifar100-20t-keep/uniform/adam0/shared_reinit-vs-shared/probe/n}{5}
\pndef{e13h/cifar100-20t-keep/uniform/adam0/shared_reinit-vs-shared/probe/p}{0.484}
\pndef{e13h/cifar100-20t-keep/uniform/adam0/shared_reinit-vs-shared/probe/wins}{3/5}
\pndef{e13h/cifar100-20t-keep/uniform/adaml21e-4/shared-vs-shared_reinit/acc/ci}{[$-$3.8, $+$6.4]}
\pndef{e13h/cifar100-20t-keep/uniform/adaml21e-4/shared-vs-shared_reinit/acc/diff}{$+$1.3}
\pndef{e13h/cifar100-20t-keep/uniform/adaml21e-4/shared-vs-shared_reinit/acc/hw}{5.1}
\pndef{e13h/cifar100-20t-keep/uniform/adaml21e-4/shared-vs-shared_reinit/acc/n}{5}
\pndef{e13h/cifar100-20t-keep/uniform/adaml21e-4/shared-vs-shared_reinit/acc/p}{0.509}
\pndef{e13h/cifar100-20t-keep/uniform/adaml21e-4/shared-vs-shared_reinit/acc/wins}{3/5}
\pndef{e13h/cifar100-20t-keep/uniform/adaml21e-4/shared-vs-shared_reinit/probe/ci}{[$-$3.1, $-$0.3]}
\pndef{e13h/cifar100-20t-keep/uniform/adaml21e-4/shared-vs-shared_reinit/probe/diff}{$-$1.7}
\pndef{e13h/cifar100-20t-keep/uniform/adaml21e-4/shared-vs-shared_reinit/probe/hw}{1.4}
\pndef{e13h/cifar100-20t-keep/uniform/adaml21e-4/shared-vs-shared_reinit/probe/n}{5}
\pndef{e13h/cifar100-20t-keep/uniform/adaml21e-4/shared-vs-shared_reinit/probe/p}{0.027}
\pndef{e13h/cifar100-20t-keep/uniform/adaml21e-4/shared-vs-shared_reinit/probe/wins}{0/5}
\pndef{e13h/cifar100-20t-keep/uniform/adaml21e-4/shared_reinit-vs-shared/acc/ci}{[$-$6.4, $+$3.8]}
\pndef{e13h/cifar100-20t-keep/uniform/adaml21e-4/shared_reinit-vs-shared/acc/diff}{$-$1.3}
\pndef{e13h/cifar100-20t-keep/uniform/adaml21e-4/shared_reinit-vs-shared/acc/hw}{5.1}
\pndef{e13h/cifar100-20t-keep/uniform/adaml21e-4/shared_reinit-vs-shared/acc/n}{5}
\pndef{e13h/cifar100-20t-keep/uniform/adaml21e-4/shared_reinit-vs-shared/acc/p}{0.509}
\pndef{e13h/cifar100-20t-keep/uniform/adaml21e-4/shared_reinit-vs-shared/acc/wins}{2/5}
\pndef{e13h/cifar100-20t-keep/uniform/adaml21e-4/shared_reinit-vs-shared/probe/ci}{[$+$0.3, $+$3.1]}
\pndef{e13h/cifar100-20t-keep/uniform/adaml21e-4/shared_reinit-vs-shared/probe/diff}{$+$1.7}
\pndef{e13h/cifar100-20t-keep/uniform/adaml21e-4/shared_reinit-vs-shared/probe/hw}{1.4}
\pndef{e13h/cifar100-20t-keep/uniform/adaml21e-4/shared_reinit-vs-shared/probe/n}{5}
\pndef{e13h/cifar100-20t-keep/uniform/adaml21e-4/shared_reinit-vs-shared/probe/p}{0.027}
\pndef{e13h/cifar100-20t-keep/uniform/adaml21e-4/shared_reinit-vs-shared/probe/wins}{5/5}
\pndef{e13h/cifar100-20t-keep/uniform/adamw0.05/shared-vs-shared_reinit/acc/ci}{[$-$2.7, $+$7.4]}
\pndef{e13h/cifar100-20t-keep/uniform/adamw0.05/shared-vs-shared_reinit/acc/diff}{$+$2.4}
\pndef{e13h/cifar100-20t-keep/uniform/adamw0.05/shared-vs-shared_reinit/acc/hw}{5.1}
\pndef{e13h/cifar100-20t-keep/uniform/adamw0.05/shared-vs-shared_reinit/acc/n}{5}
\pndef{e13h/cifar100-20t-keep/uniform/adamw0.05/shared-vs-shared_reinit/acc/p}{0.266}
\pndef{e13h/cifar100-20t-keep/uniform/adamw0.05/shared-vs-shared_reinit/acc/wins}{4/5}
\pndef{e13h/cifar100-20t-keep/uniform/adamw0.05/shared-vs-shared_reinit/probe/ci}{[$-$1.4, $+$0.1]}
\pndef{e13h/cifar100-20t-keep/uniform/adamw0.05/shared-vs-shared_reinit/probe/diff}{$-$0.7}
\pndef{e13h/cifar100-20t-keep/uniform/adamw0.05/shared-vs-shared_reinit/probe/hw}{0.8}
\pndef{e13h/cifar100-20t-keep/uniform/adamw0.05/shared-vs-shared_reinit/probe/n}{5}
\pndef{e13h/cifar100-20t-keep/uniform/adamw0.05/shared-vs-shared_reinit/probe/p}{0.077}
\pndef{e13h/cifar100-20t-keep/uniform/adamw0.05/shared-vs-shared_reinit/probe/wins}{1/5}
\pndef{e13h/cifar100-20t-keep/uniform/adamw0.05/shared_reinit-vs-shared/acc/ci}{[$-$7.4, $+$2.7]}
\pndef{e13h/cifar100-20t-keep/uniform/adamw0.05/shared_reinit-vs-shared/acc/diff}{$-$2.4}
\pndef{e13h/cifar100-20t-keep/uniform/adamw0.05/shared_reinit-vs-shared/acc/hw}{5.1}
\pndef{e13h/cifar100-20t-keep/uniform/adamw0.05/shared_reinit-vs-shared/acc/n}{5}
\pndef{e13h/cifar100-20t-keep/uniform/adamw0.05/shared_reinit-vs-shared/acc/p}{0.266}
\pndef{e13h/cifar100-20t-keep/uniform/adamw0.05/shared_reinit-vs-shared/acc/wins}{1/5}
\pndef{e13h/cifar100-20t-keep/uniform/adamw0.05/shared_reinit-vs-shared/probe/ci}{[$-$0.1, $+$1.4]}
\pndef{e13h/cifar100-20t-keep/uniform/adamw0.05/shared_reinit-vs-shared/probe/diff}{$+$0.7}
\pndef{e13h/cifar100-20t-keep/uniform/adamw0.05/shared_reinit-vs-shared/probe/hw}{0.8}
\pndef{e13h/cifar100-20t-keep/uniform/adamw0.05/shared_reinit-vs-shared/probe/n}{5}
\pndef{e13h/cifar100-20t-keep/uniform/adamw0.05/shared_reinit-vs-shared/probe/p}{0.077}
\pndef{e13h/cifar100-20t-keep/uniform/adamw0.05/shared_reinit-vs-shared/probe/wins}{4/5}
\pndef{e13h/cifar100-20t/er/adam0/separate-vs-shared/acc/ci}{[$-$0.8, $+$1.1]}
\pndef{e13h/cifar100-20t/er/adam0/separate-vs-shared/acc/diff}{$+$0.2}
\pndef{e13h/cifar100-20t/er/adam0/separate-vs-shared/acc/hw}{1.0}
\pndef{e13h/cifar100-20t/er/adam0/separate-vs-shared/acc/n}{5}
\pndef{e13h/cifar100-20t/er/adam0/separate-vs-shared/acc/p}{0.664}
\pndef{e13h/cifar100-20t/er/adam0/separate-vs-shared/acc/wins}{2/5}
\pndef{e13h/cifar100-20t/er/adam0/separate-vs-shared/probe/ci}{[$-$0.5, $+$1.0]}
\pndef{e13h/cifar100-20t/er/adam0/separate-vs-shared/probe/diff}{$+$0.2}
\pndef{e13h/cifar100-20t/er/adam0/separate-vs-shared/probe/hw}{0.7}
\pndef{e13h/cifar100-20t/er/adam0/separate-vs-shared/probe/n}{5}
\pndef{e13h/cifar100-20t/er/adam0/separate-vs-shared/probe/p}{0.453}
\pndef{e13h/cifar100-20t/er/adam0/separate-vs-shared/probe/wins}{3/5}
\pndef{e13h/cifar100-20t/er/adam0/shared-vs-separate/acc/ci}{[$-$1.1, $+$0.8]}
\pndef{e13h/cifar100-20t/er/adam0/shared-vs-separate/acc/diff}{$-$0.2}
\pndef{e13h/cifar100-20t/er/adam0/shared-vs-separate/acc/hw}{1.0}
\pndef{e13h/cifar100-20t/er/adam0/shared-vs-separate/acc/n}{5}
\pndef{e13h/cifar100-20t/er/adam0/shared-vs-separate/acc/p}{0.664}
\pndef{e13h/cifar100-20t/er/adam0/shared-vs-separate/acc/wins}{3/5}
\pndef{e13h/cifar100-20t/er/adam0/shared-vs-separate/probe/ci}{[$-$1.0, $+$0.5]}
\pndef{e13h/cifar100-20t/er/adam0/shared-vs-separate/probe/diff}{$-$0.2}
\pndef{e13h/cifar100-20t/er/adam0/shared-vs-separate/probe/hw}{0.7}
\pndef{e13h/cifar100-20t/er/adam0/shared-vs-separate/probe/n}{5}
\pndef{e13h/cifar100-20t/er/adam0/shared-vs-separate/probe/p}{0.453}
\pndef{e13h/cifar100-20t/er/adam0/shared-vs-separate/probe/wins}{2/5}
\pndef{e13h/cifar100-20t/er/adaml21e-4/separate-vs-shared/acc/ci}{[$-$0.6, $+$0.5]}
\pndef{e13h/cifar100-20t/er/adaml21e-4/separate-vs-shared/acc/diff}{0.0}
\pndef{e13h/cifar100-20t/er/adaml21e-4/separate-vs-shared/acc/hw}{0.5}
\pndef{e13h/cifar100-20t/er/adaml21e-4/separate-vs-shared/acc/n}{5}
\pndef{e13h/cifar100-20t/er/adaml21e-4/separate-vs-shared/acc/p}{0.852}
\pndef{e13h/cifar100-20t/er/adaml21e-4/separate-vs-shared/acc/wins}{3/5}
\pndef{e13h/cifar100-20t/er/adaml21e-4/separate-vs-shared/probe/ci}{[$-$0.7, $+$0.7]}
\pndef{e13h/cifar100-20t/er/adaml21e-4/separate-vs-shared/probe/diff}{0.0}
\pndef{e13h/cifar100-20t/er/adaml21e-4/separate-vs-shared/probe/hw}{0.7}
\pndef{e13h/cifar100-20t/er/adaml21e-4/separate-vs-shared/probe/n}{5}
\pndef{e13h/cifar100-20t/er/adaml21e-4/separate-vs-shared/probe/p}{0.918}
\pndef{e13h/cifar100-20t/er/adaml21e-4/separate-vs-shared/probe/wins}{4/5}
\pndef{e13h/cifar100-20t/er/adaml21e-4/shared-vs-separate/acc/ci}{[$-$0.5, $+$0.6]}
\pndef{e13h/cifar100-20t/er/adaml21e-4/shared-vs-separate/acc/diff}{0.0}
\pndef{e13h/cifar100-20t/er/adaml21e-4/shared-vs-separate/acc/hw}{0.5}
\pndef{e13h/cifar100-20t/er/adaml21e-4/shared-vs-separate/acc/n}{5}
\pndef{e13h/cifar100-20t/er/adaml21e-4/shared-vs-separate/acc/p}{0.852}
\pndef{e13h/cifar100-20t/er/adaml21e-4/shared-vs-separate/acc/wins}{2/5}
\pndef{e13h/cifar100-20t/er/adaml21e-4/shared-vs-separate/probe/ci}{[$-$0.7, $+$0.7]}
\pndef{e13h/cifar100-20t/er/adaml21e-4/shared-vs-separate/probe/diff}{0.0}
\pndef{e13h/cifar100-20t/er/adaml21e-4/shared-vs-separate/probe/hw}{0.7}
\pndef{e13h/cifar100-20t/er/adaml21e-4/shared-vs-separate/probe/n}{5}
\pndef{e13h/cifar100-20t/er/adaml21e-4/shared-vs-separate/probe/p}{0.918}
\pndef{e13h/cifar100-20t/er/adaml21e-4/shared-vs-separate/probe/wins}{1/5}
\pndef{e13h/cifar100-20t/er/adaml25e-4/separate-vs-shared/acc/ci}{[$-$2.1, $+$0.8]}
\pndef{e13h/cifar100-20t/er/adaml25e-4/separate-vs-shared/acc/diff}{$-$0.6}
\pndef{e13h/cifar100-20t/er/adaml25e-4/separate-vs-shared/acc/hw}{1.5}
\pndef{e13h/cifar100-20t/er/adaml25e-4/separate-vs-shared/acc/n}{5}
\pndef{e13h/cifar100-20t/er/adaml25e-4/separate-vs-shared/acc/p}{0.305}
\pndef{e13h/cifar100-20t/er/adaml25e-4/separate-vs-shared/acc/wins}{2/5}
\pndef{e13h/cifar100-20t/er/adaml25e-4/separate-vs-shared/probe/ci}{[$-$1.8, $+$1.1]}
\pndef{e13h/cifar100-20t/er/adaml25e-4/separate-vs-shared/probe/diff}{$-$0.3}
\pndef{e13h/cifar100-20t/er/adaml25e-4/separate-vs-shared/probe/hw}{1.4}
\pndef{e13h/cifar100-20t/er/adaml25e-4/separate-vs-shared/probe/n}{5}
\pndef{e13h/cifar100-20t/er/adaml25e-4/separate-vs-shared/probe/p}{0.546}
\pndef{e13h/cifar100-20t/er/adaml25e-4/separate-vs-shared/probe/wins}{2/5}
\pndef{e13h/cifar100-20t/er/adaml25e-4/shared-vs-separate/acc/ci}{[$-$0.8, $+$2.1]}
\pndef{e13h/cifar100-20t/er/adaml25e-4/shared-vs-separate/acc/diff}{$+$0.6}
\pndef{e13h/cifar100-20t/er/adaml25e-4/shared-vs-separate/acc/hw}{1.5}
\pndef{e13h/cifar100-20t/er/adaml25e-4/shared-vs-separate/acc/n}{5}
\pndef{e13h/cifar100-20t/er/adaml25e-4/shared-vs-separate/acc/p}{0.305}
\pndef{e13h/cifar100-20t/er/adaml25e-4/shared-vs-separate/acc/wins}{3/5}
\pndef{e13h/cifar100-20t/er/adaml25e-4/shared-vs-separate/probe/ci}{[$-$1.1, $+$1.8]}
\pndef{e13h/cifar100-20t/er/adaml25e-4/shared-vs-separate/probe/diff}{$+$0.3}
\pndef{e13h/cifar100-20t/er/adaml25e-4/shared-vs-separate/probe/hw}{1.4}
\pndef{e13h/cifar100-20t/er/adaml25e-4/shared-vs-separate/probe/n}{5}
\pndef{e13h/cifar100-20t/er/adaml25e-4/shared-vs-separate/probe/p}{0.546}
\pndef{e13h/cifar100-20t/er/adaml25e-4/shared-vs-separate/probe/wins}{3/5}
\pndef{e13h/cifar100-20t/er/adaml2masked5e-4/separate-vs-shared/acc/ci}{[$-$1.2, $+$0.4]}
\pndef{e13h/cifar100-20t/er/adaml2masked5e-4/separate-vs-shared/acc/diff}{$-$0.4}
\pndef{e13h/cifar100-20t/er/adaml2masked5e-4/separate-vs-shared/acc/hw}{0.8}
\pndef{e13h/cifar100-20t/er/adaml2masked5e-4/separate-vs-shared/acc/n}{5}
\pndef{e13h/cifar100-20t/er/adaml2masked5e-4/separate-vs-shared/acc/p}{0.209}
\pndef{e13h/cifar100-20t/er/adaml2masked5e-4/separate-vs-shared/acc/wins}{1/5}
\pndef{e13h/cifar100-20t/er/adaml2masked5e-4/separate-vs-shared/probe/ci}{[$-$1.0, $+$0.7]}
\pndef{e13h/cifar100-20t/er/adaml2masked5e-4/separate-vs-shared/probe/diff}{$-$0.2}
\pndef{e13h/cifar100-20t/er/adaml2masked5e-4/separate-vs-shared/probe/hw}{0.9}
\pndef{e13h/cifar100-20t/er/adaml2masked5e-4/separate-vs-shared/probe/n}{5}
\pndef{e13h/cifar100-20t/er/adaml2masked5e-4/separate-vs-shared/probe/p}{0.662}
\pndef{e13h/cifar100-20t/er/adaml2masked5e-4/separate-vs-shared/probe/wins}{3/5}
\pndef{e13h/cifar100-20t/er/adaml2masked5e-4/shared-vs-separate/acc/ci}{[$-$0.4, $+$1.2]}
\pndef{e13h/cifar100-20t/er/adaml2masked5e-4/shared-vs-separate/acc/diff}{$+$0.4}
\pndef{e13h/cifar100-20t/er/adaml2masked5e-4/shared-vs-separate/acc/hw}{0.8}
\pndef{e13h/cifar100-20t/er/adaml2masked5e-4/shared-vs-separate/acc/n}{5}
\pndef{e13h/cifar100-20t/er/adaml2masked5e-4/shared-vs-separate/acc/p}{0.209}
\pndef{e13h/cifar100-20t/er/adaml2masked5e-4/shared-vs-separate/acc/wins}{4/5}
\pndef{e13h/cifar100-20t/er/adaml2masked5e-4/shared-vs-separate/probe/ci}{[$-$0.7, $+$1.0]}
\pndef{e13h/cifar100-20t/er/adaml2masked5e-4/shared-vs-separate/probe/diff}{$+$0.2}
\pndef{e13h/cifar100-20t/er/adaml2masked5e-4/shared-vs-separate/probe/hw}{0.9}
\pndef{e13h/cifar100-20t/er/adaml2masked5e-4/shared-vs-separate/probe/n}{5}
\pndef{e13h/cifar100-20t/er/adaml2masked5e-4/shared-vs-separate/probe/p}{0.662}
\pndef{e13h/cifar100-20t/er/adaml2masked5e-4/shared-vs-separate/probe/wins}{2/5}
\pndef{e13h/cifar100-20t/er/adamw0.05/separate-vs-shared/acc/ci}{[$-$0.9, $+$0.1]}
\pndef{e13h/cifar100-20t/er/adamw0.05/separate-vs-shared/acc/diff}{$-$0.4}
\pndef{e13h/cifar100-20t/er/adamw0.05/separate-vs-shared/acc/hw}{0.5}
\pndef{e13h/cifar100-20t/er/adamw0.05/separate-vs-shared/acc/n}{5}
\pndef{e13h/cifar100-20t/er/adamw0.05/separate-vs-shared/acc/p}{0.096}
\pndef{e13h/cifar100-20t/er/adamw0.05/separate-vs-shared/acc/wins}{0/5}
\pndef{e13h/cifar100-20t/er/adamw0.05/separate-vs-shared/probe/ci}{[$-$0.8, $+$0.6]}
\pndef{e13h/cifar100-20t/er/adamw0.05/separate-vs-shared/probe/diff}{$-$0.1}
\pndef{e13h/cifar100-20t/er/adamw0.05/separate-vs-shared/probe/hw}{0.7}
\pndef{e13h/cifar100-20t/er/adamw0.05/separate-vs-shared/probe/n}{5}
\pndef{e13h/cifar100-20t/er/adamw0.05/separate-vs-shared/probe/p}{0.713}
\pndef{e13h/cifar100-20t/er/adamw0.05/separate-vs-shared/probe/wins}{2/5}
\pndef{e13h/cifar100-20t/er/adamw0.05/shared-vs-separate/acc/ci}{[$-$0.1, $+$0.9]}
\pndef{e13h/cifar100-20t/er/adamw0.05/shared-vs-separate/acc/diff}{$+$0.4}
\pndef{e13h/cifar100-20t/er/adamw0.05/shared-vs-separate/acc/hw}{0.5}
\pndef{e13h/cifar100-20t/er/adamw0.05/shared-vs-separate/acc/n}{5}
\pndef{e13h/cifar100-20t/er/adamw0.05/shared-vs-separate/acc/p}{0.096}
\pndef{e13h/cifar100-20t/er/adamw0.05/shared-vs-separate/acc/wins}{5/5}
\pndef{e13h/cifar100-20t/er/adamw0.05/shared-vs-separate/probe/ci}{[$-$0.6, $+$0.8]}
\pndef{e13h/cifar100-20t/er/adamw0.05/shared-vs-separate/probe/diff}{$+$0.1}
\pndef{e13h/cifar100-20t/er/adamw0.05/shared-vs-separate/probe/hw}{0.7}
\pndef{e13h/cifar100-20t/er/adamw0.05/shared-vs-separate/probe/n}{5}
\pndef{e13h/cifar100-20t/er/adamw0.05/shared-vs-separate/probe/p}{0.713}
\pndef{e13h/cifar100-20t/er/adamw0.05/shared-vs-separate/probe/wins}{3/5}
\pndef{e13h/cifar100-20t/er/sgd1e-4/separate-vs-shared/acc/ci}{[$-$0.7, 0.0]}
\pndef{e13h/cifar100-20t/er/sgd1e-4/separate-vs-shared/acc/diff}{$-$0.3}
\pndef{e13h/cifar100-20t/er/sgd1e-4/separate-vs-shared/acc/hw}{0.3}
\pndef{e13h/cifar100-20t/er/sgd1e-4/separate-vs-shared/acc/n}{5}
\pndef{e13h/cifar100-20t/er/sgd1e-4/separate-vs-shared/acc/p}{0.034}
\pndef{e13h/cifar100-20t/er/sgd1e-4/separate-vs-shared/acc/wins}{0/5}
\pndef{e13h/cifar100-20t/er/sgd1e-4/separate-vs-shared/probe/ci}{[$-$0.6, $-$0.1]}
\pndef{e13h/cifar100-20t/er/sgd1e-4/separate-vs-shared/probe/diff}{$-$0.3}
\pndef{e13h/cifar100-20t/er/sgd1e-4/separate-vs-shared/probe/hw}{0.2}
\pndef{e13h/cifar100-20t/er/sgd1e-4/separate-vs-shared/probe/n}{5}
\pndef{e13h/cifar100-20t/er/sgd1e-4/separate-vs-shared/probe/p}{0.016}
\pndef{e13h/cifar100-20t/er/sgd1e-4/separate-vs-shared/probe/wins}{0/5}
\pndef{e13h/cifar100-20t/er/sgd1e-4/shared-vs-separate/acc/ci}{[0.0, $+$0.7]}
\pndef{e13h/cifar100-20t/er/sgd1e-4/shared-vs-separate/acc/diff}{$+$0.3}
\pndef{e13h/cifar100-20t/er/sgd1e-4/shared-vs-separate/acc/hw}{0.3}
\pndef{e13h/cifar100-20t/er/sgd1e-4/shared-vs-separate/acc/n}{5}
\pndef{e13h/cifar100-20t/er/sgd1e-4/shared-vs-separate/acc/p}{0.034}
\pndef{e13h/cifar100-20t/er/sgd1e-4/shared-vs-separate/acc/wins}{5/5}
\pndef{e13h/cifar100-20t/er/sgd1e-4/shared-vs-separate/probe/ci}{[$+$0.1, $+$0.6]}
\pndef{e13h/cifar100-20t/er/sgd1e-4/shared-vs-separate/probe/diff}{$+$0.3}
\pndef{e13h/cifar100-20t/er/sgd1e-4/shared-vs-separate/probe/hw}{0.2}
\pndef{e13h/cifar100-20t/er/sgd1e-4/shared-vs-separate/probe/n}{5}
\pndef{e13h/cifar100-20t/er/sgd1e-4/shared-vs-separate/probe/p}{0.016}
\pndef{e13h/cifar100-20t/er/sgd1e-4/shared-vs-separate/probe/wins}{5/5}
\pndef{e13h/cifar100-20t/lwf/adam0/separate-vs-shared/acc/ci}{[$-$1.0, $+$0.7]}
\pndef{e13h/cifar100-20t/lwf/adam0/separate-vs-shared/acc/diff}{$-$0.1}
\pndef{e13h/cifar100-20t/lwf/adam0/separate-vs-shared/acc/hw}{0.8}
\pndef{e13h/cifar100-20t/lwf/adam0/separate-vs-shared/acc/n}{5}
\pndef{e13h/cifar100-20t/lwf/adam0/separate-vs-shared/acc/p}{0.653}
\pndef{e13h/cifar100-20t/lwf/adam0/separate-vs-shared/acc/wins}{3/5}
\pndef{e13h/cifar100-20t/lwf/adam0/separate-vs-shared/probe/ci}{[$-$0.4, $+$0.2]}
\pndef{e13h/cifar100-20t/lwf/adam0/separate-vs-shared/probe/diff}{$-$0.1}
\pndef{e13h/cifar100-20t/lwf/adam0/separate-vs-shared/probe/hw}{0.3}
\pndef{e13h/cifar100-20t/lwf/adam0/separate-vs-shared/probe/n}{5}
\pndef{e13h/cifar100-20t/lwf/adam0/separate-vs-shared/probe/p}{0.358}
\pndef{e13h/cifar100-20t/lwf/adam0/separate-vs-shared/probe/wins}{1/5}
\pndef{e13h/cifar100-20t/lwf/adam0/separate-vs-shared_reinit/acc/ci}{[$-$1.6, $+$1.5]}
\pndef{e13h/cifar100-20t/lwf/adam0/separate-vs-shared_reinit/acc/diff}{$-$0.1}
\pndef{e13h/cifar100-20t/lwf/adam0/separate-vs-shared_reinit/acc/hw}{1.6}
\pndef{e13h/cifar100-20t/lwf/adam0/separate-vs-shared_reinit/acc/n}{5}
\pndef{e13h/cifar100-20t/lwf/adam0/separate-vs-shared_reinit/acc/p}{0.910}
\pndef{e13h/cifar100-20t/lwf/adam0/separate-vs-shared_reinit/acc/wins}{3/5}
\pndef{e13h/cifar100-20t/lwf/adam0/separate-vs-shared_reinit/probe/ci}{[$-$0.4, $+$0.5]}
\pndef{e13h/cifar100-20t/lwf/adam0/separate-vs-shared_reinit/probe/diff}{0.0}
\pndef{e13h/cifar100-20t/lwf/adam0/separate-vs-shared_reinit/probe/hw}{0.4}
\pndef{e13h/cifar100-20t/lwf/adam0/separate-vs-shared_reinit/probe/n}{5}
\pndef{e13h/cifar100-20t/lwf/adam0/separate-vs-shared_reinit/probe/p}{0.875}
\pndef{e13h/cifar100-20t/lwf/adam0/separate-vs-shared_reinit/probe/wins}{3/5}
\pndef{e13h/cifar100-20t/lwf/adam0/shared-vs-separate/acc/ci}{[$-$0.7, $+$1.0]}
\pndef{e13h/cifar100-20t/lwf/adam0/shared-vs-separate/acc/diff}{$+$0.1}
\pndef{e13h/cifar100-20t/lwf/adam0/shared-vs-separate/acc/hw}{0.8}
\pndef{e13h/cifar100-20t/lwf/adam0/shared-vs-separate/acc/n}{5}
\pndef{e13h/cifar100-20t/lwf/adam0/shared-vs-separate/acc/p}{0.653}
\pndef{e13h/cifar100-20t/lwf/adam0/shared-vs-separate/acc/wins}{2/5}
\pndef{e13h/cifar100-20t/lwf/adam0/shared-vs-separate/probe/ci}{[$-$0.2, $+$0.4]}
\pndef{e13h/cifar100-20t/lwf/adam0/shared-vs-separate/probe/diff}{$+$0.1}
\pndef{e13h/cifar100-20t/lwf/adam0/shared-vs-separate/probe/hw}{0.3}
\pndef{e13h/cifar100-20t/lwf/adam0/shared-vs-separate/probe/n}{5}
\pndef{e13h/cifar100-20t/lwf/adam0/shared-vs-separate/probe/p}{0.358}
\pndef{e13h/cifar100-20t/lwf/adam0/shared-vs-separate/probe/wins}{4/5}
\pndef{e13h/cifar100-20t/lwf/adam0/shared-vs-shared_reinit/acc/ci}{[$-$0.8, $+$0.9]}
\pndef{e13h/cifar100-20t/lwf/adam0/shared-vs-shared_reinit/acc/diff}{$+$0.1}
\pndef{e13h/cifar100-20t/lwf/adam0/shared-vs-shared_reinit/acc/hw}{0.9}
\pndef{e13h/cifar100-20t/lwf/adam0/shared-vs-shared_reinit/acc/n}{5}
\pndef{e13h/cifar100-20t/lwf/adam0/shared-vs-shared_reinit/acc/p}{0.808}
\pndef{e13h/cifar100-20t/lwf/adam0/shared-vs-shared_reinit/acc/wins}{2/5}
\pndef{e13h/cifar100-20t/lwf/adam0/shared-vs-shared_reinit/probe/ci}{[$-$0.3, $+$0.5]}
\pndef{e13h/cifar100-20t/lwf/adam0/shared-vs-shared_reinit/probe/diff}{$+$0.1}
\pndef{e13h/cifar100-20t/lwf/adam0/shared-vs-shared_reinit/probe/hw}{0.4}
\pndef{e13h/cifar100-20t/lwf/adam0/shared-vs-shared_reinit/probe/n}{5}
\pndef{e13h/cifar100-20t/lwf/adam0/shared-vs-shared_reinit/probe/p}{0.451}
\pndef{e13h/cifar100-20t/lwf/adam0/shared-vs-shared_reinit/probe/wins}{3/5}
\pndef{e13h/cifar100-20t/lwf/adam0/shared_reinit-vs-separate/acc/ci}{[$-$1.5, $+$1.6]}
\pndef{e13h/cifar100-20t/lwf/adam0/shared_reinit-vs-separate/acc/diff}{$+$0.1}
\pndef{e13h/cifar100-20t/lwf/adam0/shared_reinit-vs-separate/acc/hw}{1.6}
\pndef{e13h/cifar100-20t/lwf/adam0/shared_reinit-vs-separate/acc/n}{5}
\pndef{e13h/cifar100-20t/lwf/adam0/shared_reinit-vs-separate/acc/p}{0.910}
\pndef{e13h/cifar100-20t/lwf/adam0/shared_reinit-vs-separate/acc/wins}{2/5}
\pndef{e13h/cifar100-20t/lwf/adam0/shared_reinit-vs-separate/probe/ci}{[$-$0.5, $+$0.4]}
\pndef{e13h/cifar100-20t/lwf/adam0/shared_reinit-vs-separate/probe/diff}{0.0}
\pndef{e13h/cifar100-20t/lwf/adam0/shared_reinit-vs-separate/probe/hw}{0.4}
\pndef{e13h/cifar100-20t/lwf/adam0/shared_reinit-vs-separate/probe/n}{5}
\pndef{e13h/cifar100-20t/lwf/adam0/shared_reinit-vs-separate/probe/p}{0.875}
\pndef{e13h/cifar100-20t/lwf/adam0/shared_reinit-vs-separate/probe/wins}{2/5}
\pndef{e13h/cifar100-20t/lwf/adam0/shared_reinit-vs-shared/acc/ci}{[$-$0.9, $+$0.8]}
\pndef{e13h/cifar100-20t/lwf/adam0/shared_reinit-vs-shared/acc/diff}{$-$0.1}
\pndef{e13h/cifar100-20t/lwf/adam0/shared_reinit-vs-shared/acc/hw}{0.9}
\pndef{e13h/cifar100-20t/lwf/adam0/shared_reinit-vs-shared/acc/n}{5}
\pndef{e13h/cifar100-20t/lwf/adam0/shared_reinit-vs-shared/acc/p}{0.808}
\pndef{e13h/cifar100-20t/lwf/adam0/shared_reinit-vs-shared/acc/wins}{3/5}
\pndef{e13h/cifar100-20t/lwf/adam0/shared_reinit-vs-shared/probe/ci}{[$-$0.5, $+$0.3]}
\pndef{e13h/cifar100-20t/lwf/adam0/shared_reinit-vs-shared/probe/diff}{$-$0.1}
\pndef{e13h/cifar100-20t/lwf/adam0/shared_reinit-vs-shared/probe/hw}{0.4}
\pndef{e13h/cifar100-20t/lwf/adam0/shared_reinit-vs-shared/probe/n}{5}
\pndef{e13h/cifar100-20t/lwf/adam0/shared_reinit-vs-shared/probe/p}{0.451}
\pndef{e13h/cifar100-20t/lwf/adam0/shared_reinit-vs-shared/probe/wins}{2/5}
\pndef{e13h/cifar100-20t/lwf/adaml21e-4/separate-vs-shared/acc/ci}{[$-$1.9, $+$2.3]}
\pndef{e13h/cifar100-20t/lwf/adaml21e-4/separate-vs-shared/acc/diff}{$+$0.2}
\pndef{e13h/cifar100-20t/lwf/adaml21e-4/separate-vs-shared/acc/hw}{2.1}
\pndef{e13h/cifar100-20t/lwf/adaml21e-4/separate-vs-shared/acc/n}{5}
\pndef{e13h/cifar100-20t/lwf/adaml21e-4/separate-vs-shared/acc/p}{0.838}
\pndef{e13h/cifar100-20t/lwf/adaml21e-4/separate-vs-shared/acc/wins}{2/5}
\pndef{e13h/cifar100-20t/lwf/adaml21e-4/separate-vs-shared/probe/ci}{[$-$0.8, $+$0.7]}
\pndef{e13h/cifar100-20t/lwf/adaml21e-4/separate-vs-shared/probe/diff}{$-$0.1}
\pndef{e13h/cifar100-20t/lwf/adaml21e-4/separate-vs-shared/probe/hw}{0.7}
\pndef{e13h/cifar100-20t/lwf/adaml21e-4/separate-vs-shared/probe/n}{5}
\pndef{e13h/cifar100-20t/lwf/adaml21e-4/separate-vs-shared/probe/p}{0.793}
\pndef{e13h/cifar100-20t/lwf/adaml21e-4/separate-vs-shared/probe/wins}{2/5}
\pndef{e13h/cifar100-20t/lwf/adaml21e-4/separate-vs-shared_reinit/acc/ci}{[$-$13.9, $-$6.5]}
\pndef{e13h/cifar100-20t/lwf/adaml21e-4/separate-vs-shared_reinit/acc/diff}{$-$10.2}
\pndef{e13h/cifar100-20t/lwf/adaml21e-4/separate-vs-shared_reinit/acc/hw}{3.7}
\pndef{e13h/cifar100-20t/lwf/adaml21e-4/separate-vs-shared_reinit/acc/n}{5}
\pndef{e13h/cifar100-20t/lwf/adaml21e-4/separate-vs-shared_reinit/acc/p}{0.002}
\pndef{e13h/cifar100-20t/lwf/adaml21e-4/separate-vs-shared_reinit/acc/wins}{0/5}
\pndef{e13h/cifar100-20t/lwf/adaml21e-4/separate-vs-shared_reinit/probe/ci}{[$-$2.9, $-$1.2]}
\pndef{e13h/cifar100-20t/lwf/adaml21e-4/separate-vs-shared_reinit/probe/diff}{$-$2.1}
\pndef{e13h/cifar100-20t/lwf/adaml21e-4/separate-vs-shared_reinit/probe/hw}{0.9}
\pndef{e13h/cifar100-20t/lwf/adaml21e-4/separate-vs-shared_reinit/probe/n}{5}
\pndef{e13h/cifar100-20t/lwf/adaml21e-4/separate-vs-shared_reinit/probe/p}{0.003}
\pndef{e13h/cifar100-20t/lwf/adaml21e-4/separate-vs-shared_reinit/probe/wins}{0/5}
\pndef{e13h/cifar100-20t/lwf/adaml21e-4/shared-vs-separate/acc/ci}{[$-$2.3, $+$1.9]}
\pndef{e13h/cifar100-20t/lwf/adaml21e-4/shared-vs-separate/acc/diff}{$-$0.2}
\pndef{e13h/cifar100-20t/lwf/adaml21e-4/shared-vs-separate/acc/hw}{2.1}
\pndef{e13h/cifar100-20t/lwf/adaml21e-4/shared-vs-separate/acc/n}{5}
\pndef{e13h/cifar100-20t/lwf/adaml21e-4/shared-vs-separate/acc/p}{0.838}
\pndef{e13h/cifar100-20t/lwf/adaml21e-4/shared-vs-separate/acc/wins}{3/5}
\pndef{e13h/cifar100-20t/lwf/adaml21e-4/shared-vs-separate/probe/ci}{[$-$0.7, $+$0.8]}
\pndef{e13h/cifar100-20t/lwf/adaml21e-4/shared-vs-separate/probe/diff}{$+$0.1}
\pndef{e13h/cifar100-20t/lwf/adaml21e-4/shared-vs-separate/probe/hw}{0.7}
\pndef{e13h/cifar100-20t/lwf/adaml21e-4/shared-vs-separate/probe/n}{5}
\pndef{e13h/cifar100-20t/lwf/adaml21e-4/shared-vs-separate/probe/p}{0.793}
\pndef{e13h/cifar100-20t/lwf/adaml21e-4/shared-vs-separate/probe/wins}{3/5}
\pndef{e13h/cifar100-20t/lwf/adaml21e-4/shared-vs-shared_reinit/acc/ci}{[$-$13.0, $-$7.7]}
\pndef{e13h/cifar100-20t/lwf/adaml21e-4/shared-vs-shared_reinit/acc/diff}{$-$10.3}
\pndef{e13h/cifar100-20t/lwf/adaml21e-4/shared-vs-shared_reinit/acc/hw}{2.7}
\pndef{e13h/cifar100-20t/lwf/adaml21e-4/shared-vs-shared_reinit/acc/n}{5}
\pndef{e13h/cifar100-20t/lwf/adaml21e-4/shared-vs-shared_reinit/acc/p}{$<$0.001}
\pndef{e13h/cifar100-20t/lwf/adaml21e-4/shared-vs-shared_reinit/acc/wins}{0/5}
\pndef{e13h/cifar100-20t/lwf/adaml21e-4/shared-vs-shared_reinit/probe/ci}{[$-$3.2, $-$0.8]}
\pndef{e13h/cifar100-20t/lwf/adaml21e-4/shared-vs-shared_reinit/probe/diff}{$-$2.0}
\pndef{e13h/cifar100-20t/lwf/adaml21e-4/shared-vs-shared_reinit/probe/hw}{1.2}
\pndef{e13h/cifar100-20t/lwf/adaml21e-4/shared-vs-shared_reinit/probe/n}{5}
\pndef{e13h/cifar100-20t/lwf/adaml21e-4/shared-vs-shared_reinit/probe/p}{0.010}
\pndef{e13h/cifar100-20t/lwf/adaml21e-4/shared-vs-shared_reinit/probe/wins}{0/5}
\pndef{e13h/cifar100-20t/lwf/adaml21e-4/shared_reinit-vs-separate/acc/ci}{[$+$6.5, $+$13.9]}
\pndef{e13h/cifar100-20t/lwf/adaml21e-4/shared_reinit-vs-separate/acc/diff}{$+$10.2}
\pndef{e13h/cifar100-20t/lwf/adaml21e-4/shared_reinit-vs-separate/acc/hw}{3.7}
\pndef{e13h/cifar100-20t/lwf/adaml21e-4/shared_reinit-vs-separate/acc/n}{5}
\pndef{e13h/cifar100-20t/lwf/adaml21e-4/shared_reinit-vs-separate/acc/p}{0.002}
\pndef{e13h/cifar100-20t/lwf/adaml21e-4/shared_reinit-vs-separate/acc/wins}{5/5}
\pndef{e13h/cifar100-20t/lwf/adaml21e-4/shared_reinit-vs-separate/probe/ci}{[$+$1.2, $+$2.9]}
\pndef{e13h/cifar100-20t/lwf/adaml21e-4/shared_reinit-vs-separate/probe/diff}{$+$2.1}
\pndef{e13h/cifar100-20t/lwf/adaml21e-4/shared_reinit-vs-separate/probe/hw}{0.9}
\pndef{e13h/cifar100-20t/lwf/adaml21e-4/shared_reinit-vs-separate/probe/n}{5}
\pndef{e13h/cifar100-20t/lwf/adaml21e-4/shared_reinit-vs-separate/probe/p}{0.003}
\pndef{e13h/cifar100-20t/lwf/adaml21e-4/shared_reinit-vs-separate/probe/wins}{5/5}
\pndef{e13h/cifar100-20t/lwf/adaml21e-4/shared_reinit-vs-shared/acc/ci}{[$+$7.7, $+$13.0]}
\pndef{e13h/cifar100-20t/lwf/adaml21e-4/shared_reinit-vs-shared/acc/diff}{$+$10.3}
\pndef{e13h/cifar100-20t/lwf/adaml21e-4/shared_reinit-vs-shared/acc/hw}{2.7}
\pndef{e13h/cifar100-20t/lwf/adaml21e-4/shared_reinit-vs-shared/acc/n}{5}
\pndef{e13h/cifar100-20t/lwf/adaml21e-4/shared_reinit-vs-shared/acc/p}{$<$0.001}
\pndef{e13h/cifar100-20t/lwf/adaml21e-4/shared_reinit-vs-shared/acc/wins}{5/5}
\pndef{e13h/cifar100-20t/lwf/adaml21e-4/shared_reinit-vs-shared/probe/ci}{[$+$0.8, $+$3.2]}
\pndef{e13h/cifar100-20t/lwf/adaml21e-4/shared_reinit-vs-shared/probe/diff}{$+$2.0}
\pndef{e13h/cifar100-20t/lwf/adaml21e-4/shared_reinit-vs-shared/probe/hw}{1.2}
\pndef{e13h/cifar100-20t/lwf/adaml21e-4/shared_reinit-vs-shared/probe/n}{5}
\pndef{e13h/cifar100-20t/lwf/adaml21e-4/shared_reinit-vs-shared/probe/p}{0.010}
\pndef{e13h/cifar100-20t/lwf/adaml21e-4/shared_reinit-vs-shared/probe/wins}{5/5}
\pndef{e13h/cifar100-20t/lwf/adaml25e-4/separate-vs-shared/acc/ci}{[$-$3.0, $+$0.7]}
\pndef{e13h/cifar100-20t/lwf/adaml25e-4/separate-vs-shared/acc/diff}{$-$1.2}
\pndef{e13h/cifar100-20t/lwf/adaml25e-4/separate-vs-shared/acc/hw}{1.9}
\pndef{e13h/cifar100-20t/lwf/adaml25e-4/separate-vs-shared/acc/n}{5}
\pndef{e13h/cifar100-20t/lwf/adaml25e-4/separate-vs-shared/acc/p}{0.167}
\pndef{e13h/cifar100-20t/lwf/adaml25e-4/separate-vs-shared/acc/wins}{1/5}
\pndef{e13h/cifar100-20t/lwf/adaml25e-4/separate-vs-shared/probe/ci}{[$-$3.6, $+$3.3]}
\pndef{e13h/cifar100-20t/lwf/adaml25e-4/separate-vs-shared/probe/diff}{$-$0.1}
\pndef{e13h/cifar100-20t/lwf/adaml25e-4/separate-vs-shared/probe/hw}{3.5}
\pndef{e13h/cifar100-20t/lwf/adaml25e-4/separate-vs-shared/probe/n}{5}
\pndef{e13h/cifar100-20t/lwf/adaml25e-4/separate-vs-shared/probe/p}{0.911}
\pndef{e13h/cifar100-20t/lwf/adaml25e-4/separate-vs-shared/probe/wins}{3/5}
\pndef{e13h/cifar100-20t/lwf/adaml25e-4/separate-vs-shared_reinit/acc/ci}{[$-$14.9, $-$1.6]}
\pndef{e13h/cifar100-20t/lwf/adaml25e-4/separate-vs-shared_reinit/acc/diff}{$-$8.2}
\pndef{e13h/cifar100-20t/lwf/adaml25e-4/separate-vs-shared_reinit/acc/hw}{6.6}
\pndef{e13h/cifar100-20t/lwf/adaml25e-4/separate-vs-shared_reinit/acc/n}{5}
\pndef{e13h/cifar100-20t/lwf/adaml25e-4/separate-vs-shared_reinit/acc/p}{0.026}
\pndef{e13h/cifar100-20t/lwf/adaml25e-4/separate-vs-shared_reinit/acc/wins}{0/5}
\pndef{e13h/cifar100-20t/lwf/adaml25e-4/separate-vs-shared_reinit/probe/ci}{[$-$11.7, $-$3.1]}
\pndef{e13h/cifar100-20t/lwf/adaml25e-4/separate-vs-shared_reinit/probe/diff}{$-$7.4}
\pndef{e13h/cifar100-20t/lwf/adaml25e-4/separate-vs-shared_reinit/probe/hw}{4.3}
\pndef{e13h/cifar100-20t/lwf/adaml25e-4/separate-vs-shared_reinit/probe/n}{5}
\pndef{e13h/cifar100-20t/lwf/adaml25e-4/separate-vs-shared_reinit/probe/p}{0.009}
\pndef{e13h/cifar100-20t/lwf/adaml25e-4/separate-vs-shared_reinit/probe/wins}{0/5}
\pndef{e13h/cifar100-20t/lwf/adaml25e-4/shared-vs-separate/acc/ci}{[$-$0.7, $+$3.0]}
\pndef{e13h/cifar100-20t/lwf/adaml25e-4/shared-vs-separate/acc/diff}{$+$1.2}
\pndef{e13h/cifar100-20t/lwf/adaml25e-4/shared-vs-separate/acc/hw}{1.9}
\pndef{e13h/cifar100-20t/lwf/adaml25e-4/shared-vs-separate/acc/n}{5}
\pndef{e13h/cifar100-20t/lwf/adaml25e-4/shared-vs-separate/acc/p}{0.167}
\pndef{e13h/cifar100-20t/lwf/adaml25e-4/shared-vs-separate/acc/wins}{4/5}
\pndef{e13h/cifar100-20t/lwf/adaml25e-4/shared-vs-separate/probe/ci}{[$-$3.3, $+$3.6]}
\pndef{e13h/cifar100-20t/lwf/adaml25e-4/shared-vs-separate/probe/diff}{$+$0.1}
\pndef{e13h/cifar100-20t/lwf/adaml25e-4/shared-vs-separate/probe/hw}{3.5}
\pndef{e13h/cifar100-20t/lwf/adaml25e-4/shared-vs-separate/probe/n}{5}
\pndef{e13h/cifar100-20t/lwf/adaml25e-4/shared-vs-separate/probe/p}{0.911}
\pndef{e13h/cifar100-20t/lwf/adaml25e-4/shared-vs-separate/probe/wins}{2/5}
\pndef{e13h/cifar100-20t/lwf/adaml25e-4/shared-vs-shared_reinit/acc/ci}{[$-$12.0, $-$2.2]}
\pndef{e13h/cifar100-20t/lwf/adaml25e-4/shared-vs-shared_reinit/acc/diff}{$-$7.1}
\pndef{e13h/cifar100-20t/lwf/adaml25e-4/shared-vs-shared_reinit/acc/hw}{4.9}
\pndef{e13h/cifar100-20t/lwf/adaml25e-4/shared-vs-shared_reinit/acc/n}{5}
\pndef{e13h/cifar100-20t/lwf/adaml25e-4/shared-vs-shared_reinit/acc/p}{0.016}
\pndef{e13h/cifar100-20t/lwf/adaml25e-4/shared-vs-shared_reinit/acc/wins}{0/5}
\pndef{e13h/cifar100-20t/lwf/adaml25e-4/shared-vs-shared_reinit/probe/ci}{[$-$9.8, $-$4.8]}
\pndef{e13h/cifar100-20t/lwf/adaml25e-4/shared-vs-shared_reinit/probe/diff}{$-$7.3}
\pndef{e13h/cifar100-20t/lwf/adaml25e-4/shared-vs-shared_reinit/probe/hw}{2.5}
\pndef{e13h/cifar100-20t/lwf/adaml25e-4/shared-vs-shared_reinit/probe/n}{5}
\pndef{e13h/cifar100-20t/lwf/adaml25e-4/shared-vs-shared_reinit/probe/p}{0.001}
\pndef{e13h/cifar100-20t/lwf/adaml25e-4/shared-vs-shared_reinit/probe/wins}{0/5}
\pndef{e13h/cifar100-20t/lwf/adaml25e-4/shared_reinit-vs-separate/acc/ci}{[$+$1.6, $+$14.9]}
\pndef{e13h/cifar100-20t/lwf/adaml25e-4/shared_reinit-vs-separate/acc/diff}{$+$8.2}
\pndef{e13h/cifar100-20t/lwf/adaml25e-4/shared_reinit-vs-separate/acc/hw}{6.6}
\pndef{e13h/cifar100-20t/lwf/adaml25e-4/shared_reinit-vs-separate/acc/n}{5}
\pndef{e13h/cifar100-20t/lwf/adaml25e-4/shared_reinit-vs-separate/acc/p}{0.026}
\pndef{e13h/cifar100-20t/lwf/adaml25e-4/shared_reinit-vs-separate/acc/wins}{5/5}
\pndef{e13h/cifar100-20t/lwf/adaml25e-4/shared_reinit-vs-separate/probe/ci}{[$+$3.1, $+$11.7]}
\pndef{e13h/cifar100-20t/lwf/adaml25e-4/shared_reinit-vs-separate/probe/diff}{$+$7.4}
\pndef{e13h/cifar100-20t/lwf/adaml25e-4/shared_reinit-vs-separate/probe/hw}{4.3}
\pndef{e13h/cifar100-20t/lwf/adaml25e-4/shared_reinit-vs-separate/probe/n}{5}
\pndef{e13h/cifar100-20t/lwf/adaml25e-4/shared_reinit-vs-separate/probe/p}{0.009}
\pndef{e13h/cifar100-20t/lwf/adaml25e-4/shared_reinit-vs-separate/probe/wins}{5/5}
\pndef{e13h/cifar100-20t/lwf/adaml25e-4/shared_reinit-vs-shared/acc/ci}{[$+$2.2, $+$12.0]}
\pndef{e13h/cifar100-20t/lwf/adaml25e-4/shared_reinit-vs-shared/acc/diff}{$+$7.1}
\pndef{e13h/cifar100-20t/lwf/adaml25e-4/shared_reinit-vs-shared/acc/hw}{4.9}
\pndef{e13h/cifar100-20t/lwf/adaml25e-4/shared_reinit-vs-shared/acc/n}{5}
\pndef{e13h/cifar100-20t/lwf/adaml25e-4/shared_reinit-vs-shared/acc/p}{0.016}
\pndef{e13h/cifar100-20t/lwf/adaml25e-4/shared_reinit-vs-shared/acc/wins}{5/5}
\pndef{e13h/cifar100-20t/lwf/adaml25e-4/shared_reinit-vs-shared/probe/ci}{[$+$4.8, $+$9.8]}
\pndef{e13h/cifar100-20t/lwf/adaml25e-4/shared_reinit-vs-shared/probe/diff}{$+$7.3}
\pndef{e13h/cifar100-20t/lwf/adaml25e-4/shared_reinit-vs-shared/probe/hw}{2.5}
\pndef{e13h/cifar100-20t/lwf/adaml25e-4/shared_reinit-vs-shared/probe/n}{5}
\pndef{e13h/cifar100-20t/lwf/adaml25e-4/shared_reinit-vs-shared/probe/p}{0.001}
\pndef{e13h/cifar100-20t/lwf/adaml25e-4/shared_reinit-vs-shared/probe/wins}{5/5}
\pndef{e13h/cifar100-20t/uniform/adam0/separate-vs-shared/acc/ci}{[$-$4.4, $+$7.9]}
\pndef{e13h/cifar100-20t/uniform/adam0/separate-vs-shared/acc/diff}{$+$1.8}
\pndef{e13h/cifar100-20t/uniform/adam0/separate-vs-shared/acc/hw}{6.2}
\pndef{e13h/cifar100-20t/uniform/adam0/separate-vs-shared/acc/n}{5}
\pndef{e13h/cifar100-20t/uniform/adam0/separate-vs-shared/acc/p}{0.469}
\pndef{e13h/cifar100-20t/uniform/adam0/separate-vs-shared/acc/wins}{3/5}
\pndef{e13h/cifar100-20t/uniform/adam0/separate-vs-shared/probe/ci}{[$-$1.3, $+$2.2]}
\pndef{e13h/cifar100-20t/uniform/adam0/separate-vs-shared/probe/diff}{$+$0.5}
\pndef{e13h/cifar100-20t/uniform/adam0/separate-vs-shared/probe/hw}{1.7}
\pndef{e13h/cifar100-20t/uniform/adam0/separate-vs-shared/probe/n}{5}
\pndef{e13h/cifar100-20t/uniform/adam0/separate-vs-shared/probe/p}{0.501}
\pndef{e13h/cifar100-20t/uniform/adam0/separate-vs-shared/probe/wins}{3/5}
\pndef{e13h/cifar100-20t/uniform/adam0/separate-vs-shared_reinit/acc/ci}{[$-$6.9, $+$10.7]}
\pndef{e13h/cifar100-20t/uniform/adam0/separate-vs-shared_reinit/acc/diff}{$+$1.9}
\pndef{e13h/cifar100-20t/uniform/adam0/separate-vs-shared_reinit/acc/hw}{8.8}
\pndef{e13h/cifar100-20t/uniform/adam0/separate-vs-shared_reinit/acc/n}{5}
\pndef{e13h/cifar100-20t/uniform/adam0/separate-vs-shared_reinit/acc/p}{0.588}
\pndef{e13h/cifar100-20t/uniform/adam0/separate-vs-shared_reinit/acc/wins}{3/5}
\pndef{e13h/cifar100-20t/uniform/adam0/separate-vs-shared_reinit/probe/ci}{[$-$0.4, $+$0.7]}
\pndef{e13h/cifar100-20t/uniform/adam0/separate-vs-shared_reinit/probe/diff}{$+$0.1}
\pndef{e13h/cifar100-20t/uniform/adam0/separate-vs-shared_reinit/probe/hw}{0.6}
\pndef{e13h/cifar100-20t/uniform/adam0/separate-vs-shared_reinit/probe/n}{5}
\pndef{e13h/cifar100-20t/uniform/adam0/separate-vs-shared_reinit/probe/p}{0.535}
\pndef{e13h/cifar100-20t/uniform/adam0/separate-vs-shared_reinit/probe/wins}{4/5}
\pndef{e13h/cifar100-20t/uniform/adam0/shared-vs-separate/acc/ci}{[$-$7.9, $+$4.4]}
\pndef{e13h/cifar100-20t/uniform/adam0/shared-vs-separate/acc/diff}{$-$1.8}
\pndef{e13h/cifar100-20t/uniform/adam0/shared-vs-separate/acc/hw}{6.2}
\pndef{e13h/cifar100-20t/uniform/adam0/shared-vs-separate/acc/n}{5}
\pndef{e13h/cifar100-20t/uniform/adam0/shared-vs-separate/acc/p}{0.469}
\pndef{e13h/cifar100-20t/uniform/adam0/shared-vs-separate/acc/wins}{2/5}
\pndef{e13h/cifar100-20t/uniform/adam0/shared-vs-separate/probe/ci}{[$-$2.2, $+$1.3]}
\pndef{e13h/cifar100-20t/uniform/adam0/shared-vs-separate/probe/diff}{$-$0.5}
\pndef{e13h/cifar100-20t/uniform/adam0/shared-vs-separate/probe/hw}{1.7}
\pndef{e13h/cifar100-20t/uniform/adam0/shared-vs-separate/probe/n}{5}
\pndef{e13h/cifar100-20t/uniform/adam0/shared-vs-separate/probe/p}{0.501}
\pndef{e13h/cifar100-20t/uniform/adam0/shared-vs-separate/probe/wins}{2/5}
\pndef{e13h/cifar100-20t/uniform/adam0/shared-vs-shared_reinit/acc/ci}{[$-$3.5, $+$3.7]}
\pndef{e13h/cifar100-20t/uniform/adam0/shared-vs-shared_reinit/acc/diff}{$+$0.1}
\pndef{e13h/cifar100-20t/uniform/adam0/shared-vs-shared_reinit/acc/hw}{3.6}
\pndef{e13h/cifar100-20t/uniform/adam0/shared-vs-shared_reinit/acc/n}{5}
\pndef{e13h/cifar100-20t/uniform/adam0/shared-vs-shared_reinit/acc/p}{0.946}
\pndef{e13h/cifar100-20t/uniform/adam0/shared-vs-shared_reinit/acc/wins}{2/5}
\pndef{e13h/cifar100-20t/uniform/adam0/shared-vs-shared_reinit/probe/ci}{[$-$1.8, $+$1.2]}
\pndef{e13h/cifar100-20t/uniform/adam0/shared-vs-shared_reinit/probe/diff}{$-$0.3}
\pndef{e13h/cifar100-20t/uniform/adam0/shared-vs-shared_reinit/probe/hw}{1.5}
\pndef{e13h/cifar100-20t/uniform/adam0/shared-vs-shared_reinit/probe/n}{5}
\pndef{e13h/cifar100-20t/uniform/adam0/shared-vs-shared_reinit/probe/p}{0.584}
\pndef{e13h/cifar100-20t/uniform/adam0/shared-vs-shared_reinit/probe/wins}{2/5}
\pndef{e13h/cifar100-20t/uniform/adam0/shared_reinit-vs-separate/acc/ci}{[$-$10.7, $+$6.9]}
\pndef{e13h/cifar100-20t/uniform/adam0/shared_reinit-vs-separate/acc/diff}{$-$1.9}
\pndef{e13h/cifar100-20t/uniform/adam0/shared_reinit-vs-separate/acc/hw}{8.8}
\pndef{e13h/cifar100-20t/uniform/adam0/shared_reinit-vs-separate/acc/n}{5}
\pndef{e13h/cifar100-20t/uniform/adam0/shared_reinit-vs-separate/acc/p}{0.588}
\pndef{e13h/cifar100-20t/uniform/adam0/shared_reinit-vs-separate/acc/wins}{2/5}
\pndef{e13h/cifar100-20t/uniform/adam0/shared_reinit-vs-separate/probe/ci}{[$-$0.7, $+$0.4]}
\pndef{e13h/cifar100-20t/uniform/adam0/shared_reinit-vs-separate/probe/diff}{$-$0.1}
\pndef{e13h/cifar100-20t/uniform/adam0/shared_reinit-vs-separate/probe/hw}{0.6}
\pndef{e13h/cifar100-20t/uniform/adam0/shared_reinit-vs-separate/probe/n}{5}
\pndef{e13h/cifar100-20t/uniform/adam0/shared_reinit-vs-separate/probe/p}{0.535}
\pndef{e13h/cifar100-20t/uniform/adam0/shared_reinit-vs-separate/probe/wins}{1/5}
\pndef{e13h/cifar100-20t/uniform/adam0/shared_reinit-vs-shared/acc/ci}{[$-$3.7, $+$3.5]}
\pndef{e13h/cifar100-20t/uniform/adam0/shared_reinit-vs-shared/acc/diff}{$-$0.1}
\pndef{e13h/cifar100-20t/uniform/adam0/shared_reinit-vs-shared/acc/hw}{3.6}
\pndef{e13h/cifar100-20t/uniform/adam0/shared_reinit-vs-shared/acc/n}{5}
\pndef{e13h/cifar100-20t/uniform/adam0/shared_reinit-vs-shared/acc/p}{0.946}
\pndef{e13h/cifar100-20t/uniform/adam0/shared_reinit-vs-shared/acc/wins}{3/5}
\pndef{e13h/cifar100-20t/uniform/adam0/shared_reinit-vs-shared/probe/ci}{[$-$1.2, $+$1.8]}
\pndef{e13h/cifar100-20t/uniform/adam0/shared_reinit-vs-shared/probe/diff}{$+$0.3}
\pndef{e13h/cifar100-20t/uniform/adam0/shared_reinit-vs-shared/probe/hw}{1.5}
\pndef{e13h/cifar100-20t/uniform/adam0/shared_reinit-vs-shared/probe/n}{5}
\pndef{e13h/cifar100-20t/uniform/adam0/shared_reinit-vs-shared/probe/p}{0.584}
\pndef{e13h/cifar100-20t/uniform/adam0/shared_reinit-vs-shared/probe/wins}{3/5}
\pndef{e13h/cifar100-20t/uniform/adaml21e-4/separate-vs-shared/acc/ci}{[$+$0.6, $+$5.2]}
\pndef{e13h/cifar100-20t/uniform/adaml21e-4/separate-vs-shared/acc/diff}{$+$2.9}
\pndef{e13h/cifar100-20t/uniform/adaml21e-4/separate-vs-shared/acc/hw}{2.3}
\pndef{e13h/cifar100-20t/uniform/adaml21e-4/separate-vs-shared/acc/n}{5}
\pndef{e13h/cifar100-20t/uniform/adaml21e-4/separate-vs-shared/acc/p}{0.025}
\pndef{e13h/cifar100-20t/uniform/adaml21e-4/separate-vs-shared/acc/wins}{5/5}
\pndef{e13h/cifar100-20t/uniform/adaml21e-4/separate-vs-shared/probe/ci}{[$+$5.2, $+$8.8]}
\pndef{e13h/cifar100-20t/uniform/adaml21e-4/separate-vs-shared/probe/diff}{$+$7.0}
\pndef{e13h/cifar100-20t/uniform/adaml21e-4/separate-vs-shared/probe/hw}{1.8}
\pndef{e13h/cifar100-20t/uniform/adaml21e-4/separate-vs-shared/probe/n}{5}
\pndef{e13h/cifar100-20t/uniform/adaml21e-4/separate-vs-shared/probe/p}{$<$0.001}
\pndef{e13h/cifar100-20t/uniform/adaml21e-4/separate-vs-shared/probe/wins}{5/5}
\pndef{e13h/cifar100-20t/uniform/adaml21e-4/separate-vs-shared_reinit/acc/ci}{[$+$2.2, $+$4.7]}
\pndef{e13h/cifar100-20t/uniform/adaml21e-4/separate-vs-shared_reinit/acc/diff}{$+$3.5}
\pndef{e13h/cifar100-20t/uniform/adaml21e-4/separate-vs-shared_reinit/acc/hw}{1.3}
\pndef{e13h/cifar100-20t/uniform/adaml21e-4/separate-vs-shared_reinit/acc/n}{5}
\pndef{e13h/cifar100-20t/uniform/adaml21e-4/separate-vs-shared_reinit/acc/p}{0.002}
\pndef{e13h/cifar100-20t/uniform/adaml21e-4/separate-vs-shared_reinit/acc/wins}{5/5}
\pndef{e13h/cifar100-20t/uniform/adaml21e-4/separate-vs-shared_reinit/probe/ci}{[$-$2.4, $-$0.4]}
\pndef{e13h/cifar100-20t/uniform/adaml21e-4/separate-vs-shared_reinit/probe/diff}{$-$1.4}
\pndef{e13h/cifar100-20t/uniform/adaml21e-4/separate-vs-shared_reinit/probe/hw}{1.0}
\pndef{e13h/cifar100-20t/uniform/adaml21e-4/separate-vs-shared_reinit/probe/n}{5}
\pndef{e13h/cifar100-20t/uniform/adaml21e-4/separate-vs-shared_reinit/probe/p}{0.018}
\pndef{e13h/cifar100-20t/uniform/adaml21e-4/separate-vs-shared_reinit/probe/wins}{0/5}
\pndef{e13h/cifar100-20t/uniform/adaml21e-4/shared-vs-separate/acc/ci}{[$-$5.2, $-$0.6]}
\pndef{e13h/cifar100-20t/uniform/adaml21e-4/shared-vs-separate/acc/diff}{$-$2.9}
\pndef{e13h/cifar100-20t/uniform/adaml21e-4/shared-vs-separate/acc/hw}{2.3}
\pndef{e13h/cifar100-20t/uniform/adaml21e-4/shared-vs-separate/acc/n}{5}
\pndef{e13h/cifar100-20t/uniform/adaml21e-4/shared-vs-separate/acc/p}{0.025}
\pndef{e13h/cifar100-20t/uniform/adaml21e-4/shared-vs-separate/acc/wins}{0/5}
\pndef{e13h/cifar100-20t/uniform/adaml21e-4/shared-vs-separate/probe/ci}{[$-$8.8, $-$5.2]}
\pndef{e13h/cifar100-20t/uniform/adaml21e-4/shared-vs-separate/probe/diff}{$-$7.0}
\pndef{e13h/cifar100-20t/uniform/adaml21e-4/shared-vs-separate/probe/hw}{1.8}
\pndef{e13h/cifar100-20t/uniform/adaml21e-4/shared-vs-separate/probe/n}{5}
\pndef{e13h/cifar100-20t/uniform/adaml21e-4/shared-vs-separate/probe/p}{$<$0.001}
\pndef{e13h/cifar100-20t/uniform/adaml21e-4/shared-vs-separate/probe/wins}{0/5}
\pndef{e13h/cifar100-20t/uniform/adaml21e-4/shared-vs-shared_reinit/acc/ci}{[$-$1.2, $+$2.3]}
\pndef{e13h/cifar100-20t/uniform/adaml21e-4/shared-vs-shared_reinit/acc/diff}{$+$0.6}
\pndef{e13h/cifar100-20t/uniform/adaml21e-4/shared-vs-shared_reinit/acc/hw}{1.8}
\pndef{e13h/cifar100-20t/uniform/adaml21e-4/shared-vs-shared_reinit/acc/n}{5}
\pndef{e13h/cifar100-20t/uniform/adaml21e-4/shared-vs-shared_reinit/acc/p}{0.435}
\pndef{e13h/cifar100-20t/uniform/adaml21e-4/shared-vs-shared_reinit/acc/wins}{3/5}
\pndef{e13h/cifar100-20t/uniform/adaml21e-4/shared-vs-shared_reinit/probe/ci}{[$-$10.3, $-$6.5]}
\pndef{e13h/cifar100-20t/uniform/adaml21e-4/shared-vs-shared_reinit/probe/diff}{$-$8.4}
\pndef{e13h/cifar100-20t/uniform/adaml21e-4/shared-vs-shared_reinit/probe/hw}{1.9}
\pndef{e13h/cifar100-20t/uniform/adaml21e-4/shared-vs-shared_reinit/probe/n}{5}
\pndef{e13h/cifar100-20t/uniform/adaml21e-4/shared-vs-shared_reinit/probe/p}{$<$0.001}
\pndef{e13h/cifar100-20t/uniform/adaml21e-4/shared-vs-shared_reinit/probe/wins}{0/5}
\pndef{e13h/cifar100-20t/uniform/adaml21e-4/shared_reinit-vs-separate/acc/ci}{[$-$4.7, $-$2.2]}
\pndef{e13h/cifar100-20t/uniform/adaml21e-4/shared_reinit-vs-separate/acc/diff}{$-$3.5}
\pndef{e13h/cifar100-20t/uniform/adaml21e-4/shared_reinit-vs-separate/acc/hw}{1.3}
\pndef{e13h/cifar100-20t/uniform/adaml21e-4/shared_reinit-vs-separate/acc/n}{5}
\pndef{e13h/cifar100-20t/uniform/adaml21e-4/shared_reinit-vs-separate/acc/p}{0.002}
\pndef{e13h/cifar100-20t/uniform/adaml21e-4/shared_reinit-vs-separate/acc/wins}{0/5}
\pndef{e13h/cifar100-20t/uniform/adaml21e-4/shared_reinit-vs-separate/probe/ci}{[$+$0.4, $+$2.4]}
\pndef{e13h/cifar100-20t/uniform/adaml21e-4/shared_reinit-vs-separate/probe/diff}{$+$1.4}
\pndef{e13h/cifar100-20t/uniform/adaml21e-4/shared_reinit-vs-separate/probe/hw}{1.0}
\pndef{e13h/cifar100-20t/uniform/adaml21e-4/shared_reinit-vs-separate/probe/n}{5}
\pndef{e13h/cifar100-20t/uniform/adaml21e-4/shared_reinit-vs-separate/probe/p}{0.018}
\pndef{e13h/cifar100-20t/uniform/adaml21e-4/shared_reinit-vs-separate/probe/wins}{5/5}
\pndef{e13h/cifar100-20t/uniform/adaml21e-4/shared_reinit-vs-shared/acc/ci}{[$-$2.3, $+$1.2]}
\pndef{e13h/cifar100-20t/uniform/adaml21e-4/shared_reinit-vs-shared/acc/diff}{$-$0.6}
\pndef{e13h/cifar100-20t/uniform/adaml21e-4/shared_reinit-vs-shared/acc/hw}{1.8}
\pndef{e13h/cifar100-20t/uniform/adaml21e-4/shared_reinit-vs-shared/acc/n}{5}
\pndef{e13h/cifar100-20t/uniform/adaml21e-4/shared_reinit-vs-shared/acc/p}{0.435}
\pndef{e13h/cifar100-20t/uniform/adaml21e-4/shared_reinit-vs-shared/acc/wins}{2/5}
\pndef{e13h/cifar100-20t/uniform/adaml21e-4/shared_reinit-vs-shared/probe/ci}{[$+$6.5, $+$10.3]}
\pndef{e13h/cifar100-20t/uniform/adaml21e-4/shared_reinit-vs-shared/probe/diff}{$+$8.4}
\pndef{e13h/cifar100-20t/uniform/adaml21e-4/shared_reinit-vs-shared/probe/hw}{1.9}
\pndef{e13h/cifar100-20t/uniform/adaml21e-4/shared_reinit-vs-shared/probe/n}{5}
\pndef{e13h/cifar100-20t/uniform/adaml21e-4/shared_reinit-vs-shared/probe/p}{$<$0.001}
\pndef{e13h/cifar100-20t/uniform/adaml21e-4/shared_reinit-vs-shared/probe/wins}{5/5}
\pndef{e13h/cifar100-20t/uniform/adaml25e-4/separate-vs-shared/acc/ci}{[$+$0.4, $+$2.8]}
\pndef{e13h/cifar100-20t/uniform/adaml25e-4/separate-vs-shared/acc/diff}{$+$1.6}
\pndef{e13h/cifar100-20t/uniform/adaml25e-4/separate-vs-shared/acc/hw}{1.2}
\pndef{e13h/cifar100-20t/uniform/adaml25e-4/separate-vs-shared/acc/n}{5}
\pndef{e13h/cifar100-20t/uniform/adaml25e-4/separate-vs-shared/acc/p}{0.019}
\pndef{e13h/cifar100-20t/uniform/adaml25e-4/separate-vs-shared/acc/wins}{5/5}
\pndef{e13h/cifar100-20t/uniform/adaml25e-4/separate-vs-shared/probe/ci}{[$+$7.5, $+$10.2]}
\pndef{e13h/cifar100-20t/uniform/adaml25e-4/separate-vs-shared/probe/diff}{$+$8.9}
\pndef{e13h/cifar100-20t/uniform/adaml25e-4/separate-vs-shared/probe/hw}{1.3}
\pndef{e13h/cifar100-20t/uniform/adaml25e-4/separate-vs-shared/probe/n}{5}
\pndef{e13h/cifar100-20t/uniform/adaml25e-4/separate-vs-shared/probe/p}{$<$0.001}
\pndef{e13h/cifar100-20t/uniform/adaml25e-4/separate-vs-shared/probe/wins}{5/5}
\pndef{e13h/cifar100-20t/uniform/adaml25e-4/separate-vs-shared_reinit/acc/ci}{[$-$0.9, $+$5.3]}
\pndef{e13h/cifar100-20t/uniform/adaml25e-4/separate-vs-shared_reinit/acc/diff}{$+$2.2}
\pndef{e13h/cifar100-20t/uniform/adaml25e-4/separate-vs-shared_reinit/acc/hw}{3.1}
\pndef{e13h/cifar100-20t/uniform/adaml25e-4/separate-vs-shared_reinit/acc/n}{5}
\pndef{e13h/cifar100-20t/uniform/adaml25e-4/separate-vs-shared_reinit/acc/p}{0.115}
\pndef{e13h/cifar100-20t/uniform/adaml25e-4/separate-vs-shared_reinit/acc/wins}{4/5}
\pndef{e13h/cifar100-20t/uniform/adaml25e-4/separate-vs-shared_reinit/probe/ci}{[$-$1.7, $+$1.0]}
\pndef{e13h/cifar100-20t/uniform/adaml25e-4/separate-vs-shared_reinit/probe/diff}{$-$0.3}
\pndef{e13h/cifar100-20t/uniform/adaml25e-4/separate-vs-shared_reinit/probe/hw}{1.3}
\pndef{e13h/cifar100-20t/uniform/adaml25e-4/separate-vs-shared_reinit/probe/n}{5}
\pndef{e13h/cifar100-20t/uniform/adaml25e-4/separate-vs-shared_reinit/probe/p}{0.546}
\pndef{e13h/cifar100-20t/uniform/adaml25e-4/separate-vs-shared_reinit/probe/wins}{2/5}
\pndef{e13h/cifar100-20t/uniform/adaml25e-4/shared-vs-separate/acc/ci}{[$-$2.8, $-$0.4]}
\pndef{e13h/cifar100-20t/uniform/adaml25e-4/shared-vs-separate/acc/diff}{$-$1.6}
\pndef{e13h/cifar100-20t/uniform/adaml25e-4/shared-vs-separate/acc/hw}{1.2}
\pndef{e13h/cifar100-20t/uniform/adaml25e-4/shared-vs-separate/acc/n}{5}
\pndef{e13h/cifar100-20t/uniform/adaml25e-4/shared-vs-separate/acc/p}{0.019}
\pndef{e13h/cifar100-20t/uniform/adaml25e-4/shared-vs-separate/acc/wins}{0/5}
\pndef{e13h/cifar100-20t/uniform/adaml25e-4/shared-vs-separate/probe/ci}{[$-$10.2, $-$7.5]}
\pndef{e13h/cifar100-20t/uniform/adaml25e-4/shared-vs-separate/probe/diff}{$-$8.9}
\pndef{e13h/cifar100-20t/uniform/adaml25e-4/shared-vs-separate/probe/hw}{1.3}
\pndef{e13h/cifar100-20t/uniform/adaml25e-4/shared-vs-separate/probe/n}{5}
\pndef{e13h/cifar100-20t/uniform/adaml25e-4/shared-vs-separate/probe/p}{$<$0.001}
\pndef{e13h/cifar100-20t/uniform/adaml25e-4/shared-vs-separate/probe/wins}{0/5}
\pndef{e13h/cifar100-20t/uniform/adaml25e-4/shared-vs-shared_reinit/acc/ci}{[$-$2.2, $+$3.4]}
\pndef{e13h/cifar100-20t/uniform/adaml25e-4/shared-vs-shared_reinit/acc/diff}{$+$0.6}
\pndef{e13h/cifar100-20t/uniform/adaml25e-4/shared-vs-shared_reinit/acc/hw}{2.8}
\pndef{e13h/cifar100-20t/uniform/adaml25e-4/shared-vs-shared_reinit/acc/n}{5}
\pndef{e13h/cifar100-20t/uniform/adaml25e-4/shared-vs-shared_reinit/acc/p}{0.578}
\pndef{e13h/cifar100-20t/uniform/adaml25e-4/shared-vs-shared_reinit/acc/wins}{3/5}
\pndef{e13h/cifar100-20t/uniform/adaml25e-4/shared-vs-shared_reinit/probe/ci}{[$-$9.7, $-$8.7]}
\pndef{e13h/cifar100-20t/uniform/adaml25e-4/shared-vs-shared_reinit/probe/diff}{$-$9.2}
\pndef{e13h/cifar100-20t/uniform/adaml25e-4/shared-vs-shared_reinit/probe/hw}{0.5}
\pndef{e13h/cifar100-20t/uniform/adaml25e-4/shared-vs-shared_reinit/probe/n}{5}
\pndef{e13h/cifar100-20t/uniform/adaml25e-4/shared-vs-shared_reinit/probe/p}{$<$0.001}
\pndef{e13h/cifar100-20t/uniform/adaml25e-4/shared-vs-shared_reinit/probe/wins}{0/5}
\pndef{e13h/cifar100-20t/uniform/adaml25e-4/shared_reinit-vs-separate/acc/ci}{[$-$5.3, $+$0.9]}
\pndef{e13h/cifar100-20t/uniform/adaml25e-4/shared_reinit-vs-separate/acc/diff}{$-$2.2}
\pndef{e13h/cifar100-20t/uniform/adaml25e-4/shared_reinit-vs-separate/acc/hw}{3.1}
\pndef{e13h/cifar100-20t/uniform/adaml25e-4/shared_reinit-vs-separate/acc/n}{5}
\pndef{e13h/cifar100-20t/uniform/adaml25e-4/shared_reinit-vs-separate/acc/p}{0.115}
\pndef{e13h/cifar100-20t/uniform/adaml25e-4/shared_reinit-vs-separate/acc/wins}{1/5}
\pndef{e13h/cifar100-20t/uniform/adaml25e-4/shared_reinit-vs-separate/probe/ci}{[$-$1.0, $+$1.7]}
\pndef{e13h/cifar100-20t/uniform/adaml25e-4/shared_reinit-vs-separate/probe/diff}{$+$0.3}
\pndef{e13h/cifar100-20t/uniform/adaml25e-4/shared_reinit-vs-separate/probe/hw}{1.3}
\pndef{e13h/cifar100-20t/uniform/adaml25e-4/shared_reinit-vs-separate/probe/n}{5}
\pndef{e13h/cifar100-20t/uniform/adaml25e-4/shared_reinit-vs-separate/probe/p}{0.546}
\pndef{e13h/cifar100-20t/uniform/adaml25e-4/shared_reinit-vs-separate/probe/wins}{3/5}
\pndef{e13h/cifar100-20t/uniform/adaml25e-4/shared_reinit-vs-shared/acc/ci}{[$-$3.4, $+$2.2]}
\pndef{e13h/cifar100-20t/uniform/adaml25e-4/shared_reinit-vs-shared/acc/diff}{$-$0.6}
\pndef{e13h/cifar100-20t/uniform/adaml25e-4/shared_reinit-vs-shared/acc/hw}{2.8}
\pndef{e13h/cifar100-20t/uniform/adaml25e-4/shared_reinit-vs-shared/acc/n}{5}
\pndef{e13h/cifar100-20t/uniform/adaml25e-4/shared_reinit-vs-shared/acc/p}{0.578}
\pndef{e13h/cifar100-20t/uniform/adaml25e-4/shared_reinit-vs-shared/acc/wins}{2/5}
\pndef{e13h/cifar100-20t/uniform/adaml25e-4/shared_reinit-vs-shared/probe/ci}{[$+$8.7, $+$9.7]}
\pndef{e13h/cifar100-20t/uniform/adaml25e-4/shared_reinit-vs-shared/probe/diff}{$+$9.2}
\pndef{e13h/cifar100-20t/uniform/adaml25e-4/shared_reinit-vs-shared/probe/hw}{0.5}
\pndef{e13h/cifar100-20t/uniform/adaml25e-4/shared_reinit-vs-shared/probe/n}{5}
\pndef{e13h/cifar100-20t/uniform/adaml25e-4/shared_reinit-vs-shared/probe/p}{$<$0.001}
\pndef{e13h/cifar100-20t/uniform/adaml25e-4/shared_reinit-vs-shared/probe/wins}{5/5}
\pndef{e13h/cifar100-20t/uniform/adaml2masked5e-4/separate-vs-shared/acc/ci}{[$-$4.8, $+$0.6]}
\pndef{e13h/cifar100-20t/uniform/adaml2masked5e-4/separate-vs-shared/acc/diff}{$-$2.1}
\pndef{e13h/cifar100-20t/uniform/adaml2masked5e-4/separate-vs-shared/acc/hw}{2.7}
\pndef{e13h/cifar100-20t/uniform/adaml2masked5e-4/separate-vs-shared/acc/n}{5}
\pndef{e13h/cifar100-20t/uniform/adaml2masked5e-4/separate-vs-shared/acc/p}{0.099}
\pndef{e13h/cifar100-20t/uniform/adaml2masked5e-4/separate-vs-shared/acc/wins}{1/5}
\pndef{e13h/cifar100-20t/uniform/adaml2masked5e-4/separate-vs-shared/probe/ci}{[$-$2.6, $+$1.4]}
\pndef{e13h/cifar100-20t/uniform/adaml2masked5e-4/separate-vs-shared/probe/diff}{$-$0.6}
\pndef{e13h/cifar100-20t/uniform/adaml2masked5e-4/separate-vs-shared/probe/hw}{2.0}
\pndef{e13h/cifar100-20t/uniform/adaml2masked5e-4/separate-vs-shared/probe/n}{5}
\pndef{e13h/cifar100-20t/uniform/adaml2masked5e-4/separate-vs-shared/probe/p}{0.440}
\pndef{e13h/cifar100-20t/uniform/adaml2masked5e-4/separate-vs-shared/probe/wins}{1/5}
\pndef{e13h/cifar100-20t/uniform/adaml2masked5e-4/shared-vs-separate/acc/ci}{[$-$0.6, $+$4.8]}
\pndef{e13h/cifar100-20t/uniform/adaml2masked5e-4/shared-vs-separate/acc/diff}{$+$2.1}
\pndef{e13h/cifar100-20t/uniform/adaml2masked5e-4/shared-vs-separate/acc/hw}{2.7}
\pndef{e13h/cifar100-20t/uniform/adaml2masked5e-4/shared-vs-separate/acc/n}{5}
\pndef{e13h/cifar100-20t/uniform/adaml2masked5e-4/shared-vs-separate/acc/p}{0.099}
\pndef{e13h/cifar100-20t/uniform/adaml2masked5e-4/shared-vs-separate/acc/wins}{4/5}
\pndef{e13h/cifar100-20t/uniform/adaml2masked5e-4/shared-vs-separate/probe/ci}{[$-$1.4, $+$2.6]}
\pndef{e13h/cifar100-20t/uniform/adaml2masked5e-4/shared-vs-separate/probe/diff}{$+$0.6}
\pndef{e13h/cifar100-20t/uniform/adaml2masked5e-4/shared-vs-separate/probe/hw}{2.0}
\pndef{e13h/cifar100-20t/uniform/adaml2masked5e-4/shared-vs-separate/probe/n}{5}
\pndef{e13h/cifar100-20t/uniform/adaml2masked5e-4/shared-vs-separate/probe/p}{0.440}
\pndef{e13h/cifar100-20t/uniform/adaml2masked5e-4/shared-vs-separate/probe/wins}{4/5}
\pndef{e13h/cifar100-20t/uniform/adamw0.05/separate-vs-shared/acc/ci}{[$-$2.5, $+$0.6]}
\pndef{e13h/cifar100-20t/uniform/adamw0.05/separate-vs-shared/acc/diff}{$-$0.9}
\pndef{e13h/cifar100-20t/uniform/adamw0.05/separate-vs-shared/acc/hw}{1.5}
\pndef{e13h/cifar100-20t/uniform/adamw0.05/separate-vs-shared/acc/n}{5}
\pndef{e13h/cifar100-20t/uniform/adamw0.05/separate-vs-shared/acc/p}{0.164}
\pndef{e13h/cifar100-20t/uniform/adamw0.05/separate-vs-shared/acc/wins}{1/5}
\pndef{e13h/cifar100-20t/uniform/adamw0.05/separate-vs-shared/probe/ci}{[$-$1.9, $+$1.5]}
\pndef{e13h/cifar100-20t/uniform/adamw0.05/separate-vs-shared/probe/diff}{$-$0.2}
\pndef{e13h/cifar100-20t/uniform/adamw0.05/separate-vs-shared/probe/hw}{1.7}
\pndef{e13h/cifar100-20t/uniform/adamw0.05/separate-vs-shared/probe/n}{5}
\pndef{e13h/cifar100-20t/uniform/adamw0.05/separate-vs-shared/probe/p}{0.750}
\pndef{e13h/cifar100-20t/uniform/adamw0.05/separate-vs-shared/probe/wins}{3/5}
\pndef{e13h/cifar100-20t/uniform/adamw0.05/shared-vs-separate/acc/ci}{[$-$0.6, $+$2.5]}
\pndef{e13h/cifar100-20t/uniform/adamw0.05/shared-vs-separate/acc/diff}{$+$0.9}
\pndef{e13h/cifar100-20t/uniform/adamw0.05/shared-vs-separate/acc/hw}{1.5}
\pndef{e13h/cifar100-20t/uniform/adamw0.05/shared-vs-separate/acc/n}{5}
\pndef{e13h/cifar100-20t/uniform/adamw0.05/shared-vs-separate/acc/p}{0.164}
\pndef{e13h/cifar100-20t/uniform/adamw0.05/shared-vs-separate/acc/wins}{4/5}
\pndef{e13h/cifar100-20t/uniform/adamw0.05/shared-vs-separate/probe/ci}{[$-$1.5, $+$1.9]}
\pndef{e13h/cifar100-20t/uniform/adamw0.05/shared-vs-separate/probe/diff}{$+$0.2}
\pndef{e13h/cifar100-20t/uniform/adamw0.05/shared-vs-separate/probe/hw}{1.7}
\pndef{e13h/cifar100-20t/uniform/adamw0.05/shared-vs-separate/probe/n}{5}
\pndef{e13h/cifar100-20t/uniform/adamw0.05/shared-vs-separate/probe/p}{0.750}
\pndef{e13h/cifar100-20t/uniform/adamw0.05/shared-vs-separate/probe/wins}{2/5}
\pndef{e13h/cifar100-20t/uniform/sgd1e-4/separate-vs-shared/acc/ci}{[$-$9.0, $+$4.3]}
\pndef{e13h/cifar100-20t/uniform/sgd1e-4/separate-vs-shared/acc/diff}{$-$2.3}
\pndef{e13h/cifar100-20t/uniform/sgd1e-4/separate-vs-shared/acc/hw}{6.7}
\pndef{e13h/cifar100-20t/uniform/sgd1e-4/separate-vs-shared/acc/n}{5}
\pndef{e13h/cifar100-20t/uniform/sgd1e-4/separate-vs-shared/acc/p}{0.388}
\pndef{e13h/cifar100-20t/uniform/sgd1e-4/separate-vs-shared/acc/wins}{1/5}
\pndef{e13h/cifar100-20t/uniform/sgd1e-4/separate-vs-shared/probe/ci}{[$-$1.9, $+$1.0]}
\pndef{e13h/cifar100-20t/uniform/sgd1e-4/separate-vs-shared/probe/diff}{$-$0.5}
\pndef{e13h/cifar100-20t/uniform/sgd1e-4/separate-vs-shared/probe/hw}{1.4}
\pndef{e13h/cifar100-20t/uniform/sgd1e-4/separate-vs-shared/probe/n}{5}
\pndef{e13h/cifar100-20t/uniform/sgd1e-4/separate-vs-shared/probe/p}{0.420}
\pndef{e13h/cifar100-20t/uniform/sgd1e-4/separate-vs-shared/probe/wins}{2/5}
\pndef{e13h/cifar100-20t/uniform/sgd1e-4/shared-vs-separate/acc/ci}{[$-$4.3, $+$9.0]}
\pndef{e13h/cifar100-20t/uniform/sgd1e-4/shared-vs-separate/acc/diff}{$+$2.3}
\pndef{e13h/cifar100-20t/uniform/sgd1e-4/shared-vs-separate/acc/hw}{6.7}
\pndef{e13h/cifar100-20t/uniform/sgd1e-4/shared-vs-separate/acc/n}{5}
\pndef{e13h/cifar100-20t/uniform/sgd1e-4/shared-vs-separate/acc/p}{0.388}
\pndef{e13h/cifar100-20t/uniform/sgd1e-4/shared-vs-separate/acc/wins}{4/5}
\pndef{e13h/cifar100-20t/uniform/sgd1e-4/shared-vs-separate/probe/ci}{[$-$1.0, $+$1.9]}
\pndef{e13h/cifar100-20t/uniform/sgd1e-4/shared-vs-separate/probe/diff}{$+$0.5}
\pndef{e13h/cifar100-20t/uniform/sgd1e-4/shared-vs-separate/probe/hw}{1.4}
\pndef{e13h/cifar100-20t/uniform/sgd1e-4/shared-vs-separate/probe/n}{5}
\pndef{e13h/cifar100-20t/uniform/sgd1e-4/shared-vs-separate/probe/p}{0.420}
\pndef{e13h/cifar100-20t/uniform/sgd1e-4/shared-vs-separate/probe/wins}{3/5}
\pndef{e13lr/cifar100-20t/er/adaml21e-4/shared/best}{74.7}
\pndef{e13lr/cifar100-20t/er/adaml21e-4/shared/bestlr}{0.0003}
\pndef{e13lr/cifar100-20t/er/adaml21e-4/shared/bestsd}{0.9}
\pndef{e13lr/cifar100-20t/er/adaml21e-4/shared/lr0.0001}{70.1}
\pndef{e13lr/cifar100-20t/er/adaml21e-4/shared/lr0.0001sd}{0.5}
\pndef{e13lr/cifar100-20t/er/adaml21e-4/shared/lr0.0003}{74.7}
\pndef{e13lr/cifar100-20t/er/adaml21e-4/shared/lr0.0003sd}{0.9}
\pndef{e13lr/cifar100-20t/er/adaml21e-4/shared/lr0.001}{73.0}
\pndef{e13lr/cifar100-20t/er/adaml21e-4/shared/lr0.001sd}{1.4}
\pndef{e13lr/cifar100-20t/er/adaml21e-4/shared/lr0.003}{70.7}
\pndef{e13lr/cifar100-20t/er/adaml21e-4/shared/lr0.003sd}{0.9}
\pndef{e13lr/cifar100-20t/er/adaml21e-4/shared/lr0.01}{69.3}
\pndef{e13lr/cifar100-20t/er/adaml21e-4/shared/lr0.01sd}{0.9}
\pndef{e13lr/cifar100-20t/er/adamw0.05/shared/best}{78.4}
\pndef{e13lr/cifar100-20t/er/adamw0.05/shared/bestlr}{0.0003}
\pndef{e13lr/cifar100-20t/er/adamw0.05/shared/bestsd}{0.6}
\pndef{e13lr/cifar100-20t/er/adamw0.05/shared/lr0.0001}{74.9}
\pndef{e13lr/cifar100-20t/er/adamw0.05/shared/lr0.0001sd}{0.2}
\pndef{e13lr/cifar100-20t/er/adamw0.05/shared/lr0.0003}{78.4}
\pndef{e13lr/cifar100-20t/er/adamw0.05/shared/lr0.0003sd}{0.6}
\pndef{e13lr/cifar100-20t/er/adamw0.05/shared/lr0.001}{77.3}
\pndef{e13lr/cifar100-20t/er/adamw0.05/shared/lr0.001sd}{0.8}
\pndef{e13lr/cifar100-20t/er/adamw0.05/shared/lr0.003}{73.4}
\pndef{e13lr/cifar100-20t/er/adamw0.05/shared/lr0.003sd}{1.4}
\pndef{e13lr/cifar100-20t/er/adamw0.05/shared/lr0.01}{71.4}
\pndef{e13lr/cifar100-20t/er/adamw0.05/shared/lr0.01sd}{1.2}
\pndef{e13lr/cifar100-20t/er/shared/adaml21e-4-vs-adamw0.05/best/ci}{[$-$4.3, $-$3.2]}
\pndef{e13lr/cifar100-20t/er/shared/adaml21e-4-vs-adamw0.05/best/diff}{$-$3.7}
\pndef{e13lr/cifar100-20t/er/shared/adaml21e-4-vs-adamw0.05/best/hw}{0.5}
\pndef{e13lr/cifar100-20t/er/shared/adaml21e-4-vs-adamw0.05/best/n}{5}
\pndef{e13lr/cifar100-20t/er/shared/adaml21e-4-vs-adamw0.05/best/p}{$<$0.001}
\pndef{e13lr/cifar100-20t/er/shared/adaml21e-4-vs-adamw0.05/best/wins}{0/5}
\pndef{e13lr/cifar100-20t/lwf/adaml21e-4/shared/best}{59.2}
\pndef{e13lr/cifar100-20t/lwf/adaml21e-4/shared/bestlr}{0.01}
\pndef{e13lr/cifar100-20t/lwf/adaml21e-4/shared/bestsd}{0.7}
\pndef{e13lr/cifar100-20t/lwf/adaml21e-4/shared/lr0.0001}{35.5}
\pndef{e13lr/cifar100-20t/lwf/adaml21e-4/shared/lr0.0001sd}{1.5}
\pndef{e13lr/cifar100-20t/lwf/adaml21e-4/shared/lr0.0003}{50.9}
\pndef{e13lr/cifar100-20t/lwf/adaml21e-4/shared/lr0.0003sd}{2.5}
\pndef{e13lr/cifar100-20t/lwf/adaml21e-4/shared/lr0.001}{54.8}
\pndef{e13lr/cifar100-20t/lwf/adaml21e-4/shared/lr0.001sd}{3.9}
\pndef{e13lr/cifar100-20t/lwf/adaml21e-4/shared/lr0.003}{56.7}
\pndef{e13lr/cifar100-20t/lwf/adaml21e-4/shared/lr0.003sd}{4.1}
\pndef{e13lr/cifar100-20t/lwf/adaml21e-4/shared/lr0.01}{59.2}
\pndef{e13lr/cifar100-20t/lwf/adaml21e-4/shared/lr0.01sd}{0.7}
\pndef{e13lr/cifar100-20t/lwf/adamw0.05/shared/best}{70.7}
\pndef{e13lr/cifar100-20t/lwf/adamw0.05/shared/bestlr}{0.001}
\pndef{e13lr/cifar100-20t/lwf/adamw0.05/shared/bestsd}{1.7}
\pndef{e13lr/cifar100-20t/lwf/adamw0.05/shared/lr0.0001}{55.6}
\pndef{e13lr/cifar100-20t/lwf/adamw0.05/shared/lr0.0001sd}{0.5}
\pndef{e13lr/cifar100-20t/lwf/adamw0.05/shared/lr0.0003}{68.7}
\pndef{e13lr/cifar100-20t/lwf/adamw0.05/shared/lr0.0003sd}{0.6}
\pndef{e13lr/cifar100-20t/lwf/adamw0.05/shared/lr0.001}{70.7}
\pndef{e13lr/cifar100-20t/lwf/adamw0.05/shared/lr0.001sd}{1.7}
\pndef{e13lr/cifar100-20t/lwf/adamw0.05/shared/lr0.003}{68.6}
\pndef{e13lr/cifar100-20t/lwf/adamw0.05/shared/lr0.003sd}{1.5}
\pndef{e13lr/cifar100-20t/lwf/adamw0.05/shared/lr0.01}{69.6}
\pndef{e13lr/cifar100-20t/lwf/adamw0.05/shared/lr0.01sd}{1.1}
\pndef{e13lr/cifar100-20t/lwf/shared/adaml21e-4-vs-adamw0.05/best/ci}{[$-$13.5, $-$8.3]}
\pndef{e13lr/cifar100-20t/lwf/shared/adaml21e-4-vs-adamw0.05/best/diff}{$-$10.9}
\pndef{e13lr/cifar100-20t/lwf/shared/adaml21e-4-vs-adamw0.05/best/hw}{2.6}
\pndef{e13lr/cifar100-20t/lwf/shared/adaml21e-4-vs-adamw0.05/best/n}{5}
\pndef{e13lr/cifar100-20t/lwf/shared/adaml21e-4-vs-adamw0.05/best/p}{$<$0.001}
\pndef{e13lr/cifar100-20t/lwf/shared/adaml21e-4-vs-adamw0.05/best/wins}{0/5}
\pndef{e13lr/cifar100-20t/uniform/adaml21e-4/shared/best}{25.1}
\pndef{e13lr/cifar100-20t/uniform/adaml21e-4/shared/bestlr}{0.0001}
\pndef{e13lr/cifar100-20t/uniform/adaml21e-4/shared/bestsd}{0.9}
\pndef{e13lr/cifar100-20t/uniform/adaml21e-4/shared/lr0.0001}{25.1}
\pndef{e13lr/cifar100-20t/uniform/adaml21e-4/shared/lr0.0001sd}{0.9}
\pndef{e13lr/cifar100-20t/uniform/adaml21e-4/shared/lr0.0003}{23.9}
\pndef{e13lr/cifar100-20t/uniform/adaml21e-4/shared/lr0.0003sd}{0.8}
\pndef{e13lr/cifar100-20t/uniform/adaml21e-4/shared/lr0.001}{23.2}
\pndef{e13lr/cifar100-20t/uniform/adaml21e-4/shared/lr0.001sd}{1.4}
\pndef{e13lr/cifar100-20t/uniform/adaml21e-4/shared/lr0.003}{23.1}
\pndef{e13lr/cifar100-20t/uniform/adaml21e-4/shared/lr0.003sd}{1.2}
\pndef{e13lr/cifar100-20t/uniform/adaml21e-4/shared/lr0.01}{24.2}
\pndef{e13lr/cifar100-20t/uniform/adaml21e-4/shared/lr0.01sd}{1.0}
\pndef{e13lr/cifar100-20t/uniform/adamw0.05/shared/best}{33.3}
\pndef{e13lr/cifar100-20t/uniform/adamw0.05/shared/bestlr}{0.01}
\pndef{e13lr/cifar100-20t/uniform/adamw0.05/shared/bestsd}{3.3}
\pndef{e13lr/cifar100-20t/uniform/adamw0.05/shared/lr0.0001}{29.5}
\pndef{e13lr/cifar100-20t/uniform/adamw0.05/shared/lr0.0001sd}{0.7}
\pndef{e13lr/cifar100-20t/uniform/adamw0.05/shared/lr0.0003}{27.3}
\pndef{e13lr/cifar100-20t/uniform/adamw0.05/shared/lr0.0003sd}{1.3}
\pndef{e13lr/cifar100-20t/uniform/adamw0.05/shared/lr0.001}{29.3}
\pndef{e13lr/cifar100-20t/uniform/adamw0.05/shared/lr0.001sd}{3.4}
\pndef{e13lr/cifar100-20t/uniform/adamw0.05/shared/lr0.003}{32.4}
\pndef{e13lr/cifar100-20t/uniform/adamw0.05/shared/lr0.003sd}{3.0}
\pndef{e13lr/cifar100-20t/uniform/adamw0.05/shared/lr0.01}{33.3}
\pndef{e13lr/cifar100-20t/uniform/adamw0.05/shared/lr0.01sd}{3.3}
\pndef{e13lr/cifar100-20t/uniform/shared/adaml21e-4-vs-adamw0.05/best/ci}{[$-$12.3, $-$4.0]}
\pndef{e13lr/cifar100-20t/uniform/shared/adaml21e-4-vs-adamw0.05/best/diff}{$-$8.2}
\pndef{e13lr/cifar100-20t/uniform/shared/adaml21e-4-vs-adamw0.05/best/hw}{4.2}
\pndef{e13lr/cifar100-20t/uniform/shared/adaml21e-4-vs-adamw0.05/best/n}{5}
\pndef{e13lr/cifar100-20t/uniform/shared/adaml21e-4-vs-adamw0.05/best/p}{0.005}
\pndef{e13lr/cifar100-20t/uniform/shared/adaml21e-4-vs-adamw0.05/best/wins}{0/5}
\pndef{e13rank/cifar10-5t/shared/n}{25}
\pndef{e13rank/cifar10-5t/shared/rho}{0.79}
\pndef{e13rank/cifar100-10t-cil/shared/n}{10}
\pndef{e13rank/cifar100-10t-cil/shared/rho}{0.95}
\pndef{e13rank/cifar100-10t/shared/n}{25}
\pndef{e13rank/cifar100-10t/shared/rho}{0.80}
\pndef{e13rank/cifar100-20t-alr0.0001/shared/n}{6}
\pndef{e13rank/cifar100-20t-alr0.0001/shared/rho}{0.83}
\pndef{e13rank/cifar100-20t-alr0.0003/shared/n}{6}
\pndef{e13rank/cifar100-20t-alr0.0003/shared/rho}{0.83}
\pndef{e13rank/cifar100-20t-alr0.003/shared/n}{6}
\pndef{e13rank/cifar100-20t-alr0.003/shared/rho}{0.54}
\pndef{e13rank/cifar100-20t-alr0.01/shared/n}{6}
\pndef{e13rank/cifar100-20t-alr0.01/shared/rho}{0.71}
\pndef{e13rank/cifar100-20t-keep/shared/n}{9}
\pndef{e13rank/cifar100-20t-keep/shared/rho}{0.70}
\pndef{e13rank/cifar100-20t/separate/n}{13}
\pndef{e13rank/cifar100-20t/separate/rho}{0.87}
\pndef{e13rank/cifar100-20t/shared/n}{25}
\pndef{e13rank/cifar100-20t/shared/rho}{0.78}
\pndef{e13rank/cifar100-5t/shared/n}{25}
\pndef{e13rank/cifar100-5t/shared/rho}{0.59}
\pndef{e14/finetune-cifar100-10t-alr0.0003/er/adaml21e-4/shared/acc}{87.7}
\pndef{e14/finetune-cifar100-10t-alr0.0003/er/adaml21e-4/shared/accsd}{0.3}
\pndef{e14/finetune-cifar100-10t-alr0.0003/er/adaml21e-4/shared/cil}{41.8}
\pndef{e14/finetune-cifar100-10t-alr0.0003/er/adaml21e-4/shared/cilsd}{0.8}
\pndef{e14/finetune-cifar100-10t-alr0.0003/er/adaml21e-4/shared/end}{86.8}
\pndef{e14/finetune-cifar100-10t-alr0.0003/er/adaml21e-4/shared/endsd}{0.3}
\pndef{e14/finetune-cifar100-10t-alr0.0003/er/adaml21e-4/shared/erasure}{-0.5}
\pndef{e14/finetune-cifar100-10t-alr0.0003/er/adaml21e-4/shared/erasurepair/ci}{[$-$0.9, $-$0.1]}
\pndef{e14/finetune-cifar100-10t-alr0.0003/er/adaml21e-4/shared/erasurepair/diff}{$-$0.5}
\pndef{e14/finetune-cifar100-10t-alr0.0003/er/adaml21e-4/shared/erasurepair/hw}{0.4}
\pndef{e14/finetune-cifar100-10t-alr0.0003/er/adaml21e-4/shared/erasurepair/n}{3}
\pndef{e14/finetune-cifar100-10t-alr0.0003/er/adaml21e-4/shared/erasurepair/p}{0.033}
\pndef{e14/finetune-cifar100-10t-alr0.0003/er/adaml21e-4/shared/erasurepair/wins}{0/3}
\pndef{e14/finetune-cifar100-10t-alr0.0003/er/adaml21e-4/shared/erasuresd}{0.2}
\pndef{e14/finetune-cifar100-10t-alr0.0003/er/adaml21e-4/shared/floss}{3.8}
\pndef{e14/finetune-cifar100-10t-alr0.0003/er/adaml21e-4/shared/flosssd}{0.1}
\pndef{e14/finetune-cifar100-10t-alr0.0003/er/adaml21e-4/shared/misfit}{5.0}
\pndef{e14/finetune-cifar100-10t-alr0.0003/er/adaml21e-4/shared/misfitsd}{0.3}
\pndef{e14/finetune-cifar100-10t-alr0.0003/er/adaml21e-4/shared/n}{3}
\pndef{e14/finetune-cifar100-10t-alr0.0003/er/adaml21e-4/shared/norm}{1.635}
\pndef{e14/finetune-cifar100-10t-alr0.0003/er/adaml21e-4/shared/normsd}{0.006}
\pndef{e14/finetune-cifar100-10t-alr0.0003/er/adaml21e-4/shared/probe}{91.8}
\pndef{e14/finetune-cifar100-10t-alr0.0003/er/adaml21e-4/shared/probeend}{95.1}
\pndef{e14/finetune-cifar100-10t-alr0.0003/er/adaml21e-4/shared/probeendsd}{0.0}
\pndef{e14/finetune-cifar100-10t-alr0.0003/er/adaml21e-4/shared/probefinal}{91.3}
\pndef{e14/finetune-cifar100-10t-alr0.0003/er/adaml21e-4/shared/probefinalsd}{0.1}
\pndef{e14/finetune-cifar100-10t-alr0.0003/er/adaml21e-4/shared/probesd}{0.1}
\pndef{e14/finetune-cifar100-10t-alr0.0003/er/adaml21e-4/shared/rec}{5.6}
\pndef{e14/finetune-cifar100-10t-alr0.0003/er/adaml21e-4/shared/recsd}{1.3}
\pndef{e14/finetune-cifar100-10t-alr0.0003/er/adaml21e-4/shared/restored}{86.3}
\pndef{e14/finetune-cifar100-10t-alr0.0003/er/adaml21e-4/shared/restoredsd}{0.3}
\pndef{e14/finetune-cifar100-10t-alr0.0003/er/adaml21e-4/shared/startnorm}{0.021}
\pndef{e14/finetune-cifar100-10t-alr0.0003/er/adaml21e-4/shared/startnormsd}{0.001}
\pndef{e14/finetune-cifar100-10t-alr0.0003/er/adaml21e-4/shared/til}{87.7}
\pndef{e14/finetune-cifar100-10t-alr0.0003/er/adaml21e-4/shared/tilsd}{0.3}
\pndef{e14/finetune-cifar100-10t-alr0.0003/er/adaml21e-4/shared/val}{87.5}
\pndef{e14/finetune-cifar100-10t-alr0.0003/er/adaml21e-4/shared/valsd}{0.6}
\pndef{e14/finetune-cifar100-10t-alr0.0003/er/adamw0.05/shared/acc}{92.1}
\pndef{e14/finetune-cifar100-10t-alr0.0003/er/adamw0.05/shared/accsd}{0.2}
\pndef{e14/finetune-cifar100-10t-alr0.0003/er/adamw0.05/shared/cil}{56.7}
\pndef{e14/finetune-cifar100-10t-alr0.0003/er/adamw0.05/shared/cilsd}{1.0}
\pndef{e14/finetune-cifar100-10t-alr0.0003/er/adamw0.05/shared/end}{91.6}
\pndef{e14/finetune-cifar100-10t-alr0.0003/er/adamw0.05/shared/endsd}{0.2}
\pndef{e14/finetune-cifar100-10t-alr0.0003/er/adamw0.05/shared/erasure}{-0.4}
\pndef{e14/finetune-cifar100-10t-alr0.0003/er/adamw0.05/shared/erasurepair/ci}{[$-$0.8, $+$0.1]}
\pndef{e14/finetune-cifar100-10t-alr0.0003/er/adamw0.05/shared/erasurepair/diff}{$-$0.4}
\pndef{e14/finetune-cifar100-10t-alr0.0003/er/adamw0.05/shared/erasurepair/hw}{0.4}
\pndef{e14/finetune-cifar100-10t-alr0.0003/er/adamw0.05/shared/erasurepair/n}{3}
\pndef{e14/finetune-cifar100-10t-alr0.0003/er/adamw0.05/shared/erasurepair/p}{0.067}
\pndef{e14/finetune-cifar100-10t-alr0.0003/er/adamw0.05/shared/erasurepair/wins}{0/3}
\pndef{e14/finetune-cifar100-10t-alr0.0003/er/adamw0.05/shared/erasuresd}{0.2}
\pndef{e14/finetune-cifar100-10t-alr0.0003/er/adamw0.05/shared/floss}{2.2}
\pndef{e14/finetune-cifar100-10t-alr0.0003/er/adamw0.05/shared/flosssd}{0.2}
\pndef{e14/finetune-cifar100-10t-alr0.0003/er/adamw0.05/shared/misfit}{2.8}
\pndef{e14/finetune-cifar100-10t-alr0.0003/er/adamw0.05/shared/misfitsd}{0.1}
\pndef{e14/finetune-cifar100-10t-alr0.0003/er/adamw0.05/shared/n}{3}
\pndef{e14/finetune-cifar100-10t-alr0.0003/er/adamw0.05/shared/norm}{1.243}
\pndef{e14/finetune-cifar100-10t-alr0.0003/er/adamw0.05/shared/normsd}{0.002}
\pndef{e14/finetune-cifar100-10t-alr0.0003/er/adamw0.05/shared/probe}{94.4}
\pndef{e14/finetune-cifar100-10t-alr0.0003/er/adamw0.05/shared/probeend}{96.2}
\pndef{e14/finetune-cifar100-10t-alr0.0003/er/adamw0.05/shared/probeendsd}{0.1}
\pndef{e14/finetune-cifar100-10t-alr0.0003/er/adamw0.05/shared/probefinal}{94.0}
\pndef{e14/finetune-cifar100-10t-alr0.0003/er/adamw0.05/shared/probefinalsd}{0.1}
\pndef{e14/finetune-cifar100-10t-alr0.0003/er/adamw0.05/shared/probesd}{0.1}
\pndef{e14/finetune-cifar100-10t-alr0.0003/er/adamw0.05/shared/rec}{19.3}
\pndef{e14/finetune-cifar100-10t-alr0.0003/er/adamw0.05/shared/recsd}{2.7}
\pndef{e14/finetune-cifar100-10t-alr0.0003/er/adamw0.05/shared/restored}{91.2}
\pndef{e14/finetune-cifar100-10t-alr0.0003/er/adamw0.05/shared/restoredsd}{0.1}
\pndef{e14/finetune-cifar100-10t-alr0.0003/er/adamw0.05/shared/startnorm}{0.990}
\pndef{e14/finetune-cifar100-10t-alr0.0003/er/adamw0.05/shared/startnormsd}{0.000}
\pndef{e14/finetune-cifar100-10t-alr0.0003/er/adamw0.05/shared/til}{92.1}
\pndef{e14/finetune-cifar100-10t-alr0.0003/er/adamw0.05/shared/tilsd}{0.2}
\pndef{e14/finetune-cifar100-10t-alr0.0003/er/adamw0.05/shared/val}{92.2}
\pndef{e14/finetune-cifar100-10t-alr0.0003/er/adamw0.05/shared/valsd}{0.3}
\pndef{e14/finetune-cifar100-10t-alr0.0003/uniform/adaml21e-4/shared/acc}{28.2}
\pndef{e14/finetune-cifar100-10t-alr0.0003/uniform/adaml21e-4/shared/accsd}{3.3}
\pndef{e14/finetune-cifar100-10t-alr0.0003/uniform/adaml21e-4/shared/cil}{9.2}
\pndef{e14/finetune-cifar100-10t-alr0.0003/uniform/adaml21e-4/shared/cilsd}{0.1}
\pndef{e14/finetune-cifar100-10t-alr0.0003/uniform/adaml21e-4/shared/end}{21.1}
\pndef{e14/finetune-cifar100-10t-alr0.0003/uniform/adaml21e-4/shared/endsd}{3.5}
\pndef{e14/finetune-cifar100-10t-alr0.0003/uniform/adaml21e-4/shared/erasure}{19.8}
\pndef{e14/finetune-cifar100-10t-alr0.0003/uniform/adaml21e-4/shared/erasurepair/ci}{[$+$12.8, $+$26.8]}
\pndef{e14/finetune-cifar100-10t-alr0.0003/uniform/adaml21e-4/shared/erasurepair/diff}{$+$19.8}
\pndef{e14/finetune-cifar100-10t-alr0.0003/uniform/adaml21e-4/shared/erasurepair/hw}{7.0}
\pndef{e14/finetune-cifar100-10t-alr0.0003/uniform/adaml21e-4/shared/erasurepair/n}{3}
\pndef{e14/finetune-cifar100-10t-alr0.0003/uniform/adaml21e-4/shared/erasurepair/p}{0.007}
\pndef{e14/finetune-cifar100-10t-alr0.0003/uniform/adaml21e-4/shared/erasurepair/wins}{3/3}
\pndef{e14/finetune-cifar100-10t-alr0.0003/uniform/adaml21e-4/shared/erasuresd}{2.8}
\pndef{e14/finetune-cifar100-10t-alr0.0003/uniform/adaml21e-4/shared/floss}{8.9}
\pndef{e14/finetune-cifar100-10t-alr0.0003/uniform/adaml21e-4/shared/flosssd}{0.1}
\pndef{e14/finetune-cifar100-10t-alr0.0003/uniform/adaml21e-4/shared/misfit}{43.5}
\pndef{e14/finetune-cifar100-10t-alr0.0003/uniform/adaml21e-4/shared/misfitsd}{1.4}
\pndef{e14/finetune-cifar100-10t-alr0.0003/uniform/adaml21e-4/shared/n}{3}
\pndef{e14/finetune-cifar100-10t-alr0.0003/uniform/adaml21e-4/shared/norm}{0.000}
\pndef{e14/finetune-cifar100-10t-alr0.0003/uniform/adaml21e-4/shared/normsd}{0.000}
\pndef{e14/finetune-cifar100-10t-alr0.0003/uniform/adaml21e-4/shared/probe}{85.3}
\pndef{e14/finetune-cifar100-10t-alr0.0003/uniform/adaml21e-4/shared/probeend}{93.3}
\pndef{e14/finetune-cifar100-10t-alr0.0003/uniform/adaml21e-4/shared/probeendsd}{0.1}
\pndef{e14/finetune-cifar100-10t-alr0.0003/uniform/adaml21e-4/shared/probefinal}{84.4}
\pndef{e14/finetune-cifar100-10t-alr0.0003/uniform/adaml21e-4/shared/probefinalsd}{0.2}
\pndef{e14/finetune-cifar100-10t-alr0.0003/uniform/adaml21e-4/shared/probesd}{0.2}
\pndef{e14/finetune-cifar100-10t-alr0.0003/uniform/adaml21e-4/shared/rec}{100.0}
\pndef{e14/finetune-cifar100-10t-alr0.0003/uniform/adaml21e-4/shared/recsd}{0.0}
\pndef{e14/finetune-cifar100-10t-alr0.0003/uniform/adaml21e-4/shared/restored}{40.9}
\pndef{e14/finetune-cifar100-10t-alr0.0003/uniform/adaml21e-4/shared/restoredsd}{1.4}
\pndef{e14/finetune-cifar100-10t-alr0.0003/uniform/adaml21e-4/shared/startnorm}{0.021}
\pndef{e14/finetune-cifar100-10t-alr0.0003/uniform/adaml21e-4/shared/startnormsd}{0.001}
\pndef{e14/finetune-cifar100-10t-alr0.0003/uniform/adaml21e-4/shared/til}{28.2}
\pndef{e14/finetune-cifar100-10t-alr0.0003/uniform/adaml21e-4/shared/tilsd}{3.3}
\pndef{e14/finetune-cifar100-10t-alr0.0003/uniform/adaml21e-4/shared/val}{28.5}
\pndef{e14/finetune-cifar100-10t-alr0.0003/uniform/adaml21e-4/shared/valsd}{3.4}
\pndef{e14/finetune-cifar100-10t-alr0.0003/uniform/adamw0.05/shared/acc}{76.0}
\pndef{e14/finetune-cifar100-10t-alr0.0003/uniform/adamw0.05/shared/accsd}{0.6}
\pndef{e14/finetune-cifar100-10t-alr0.0003/uniform/adamw0.05/shared/cil}{20.6}
\pndef{e14/finetune-cifar100-10t-alr0.0003/uniform/adamw0.05/shared/cilsd}{0.8}
\pndef{e14/finetune-cifar100-10t-alr0.0003/uniform/adamw0.05/shared/end}{73.8}
\pndef{e14/finetune-cifar100-10t-alr0.0003/uniform/adamw0.05/shared/endsd}{0.6}
\pndef{e14/finetune-cifar100-10t-alr0.0003/uniform/adamw0.05/shared/erasure}{0.0}
\pndef{e14/finetune-cifar100-10t-alr0.0003/uniform/adamw0.05/shared/erasurepair/ci}{[0.0, 0.0]}
\pndef{e14/finetune-cifar100-10t-alr0.0003/uniform/adamw0.05/shared/erasurepair/diff}{0.0}
\pndef{e14/finetune-cifar100-10t-alr0.0003/uniform/adamw0.05/shared/erasurepair/hw}{0.0}
\pndef{e14/finetune-cifar100-10t-alr0.0003/uniform/adamw0.05/shared/erasurepair/n}{3}
\pndef{e14/finetune-cifar100-10t-alr0.0003/uniform/adamw0.05/shared/erasurepair/p}{--}
\pndef{e14/finetune-cifar100-10t-alr0.0003/uniform/adamw0.05/shared/erasurepair/wins}{0/3}
\pndef{e14/finetune-cifar100-10t-alr0.0003/uniform/adamw0.05/shared/erasuresd}{0.0}
\pndef{e14/finetune-cifar100-10t-alr0.0003/uniform/adamw0.05/shared/floss}{3.7}
\pndef{e14/finetune-cifar100-10t-alr0.0003/uniform/adamw0.05/shared/flosssd}{0.2}
\pndef{e14/finetune-cifar100-10t-alr0.0003/uniform/adamw0.05/shared/misfit}{18.3}
\pndef{e14/finetune-cifar100-10t-alr0.0003/uniform/adamw0.05/shared/misfitsd}{0.5}
\pndef{e14/finetune-cifar100-10t-alr0.0003/uniform/adamw0.05/shared/n}{3}
\pndef{e14/finetune-cifar100-10t-alr0.0003/uniform/adamw0.05/shared/norm}{0.990}
\pndef{e14/finetune-cifar100-10t-alr0.0003/uniform/adamw0.05/shared/normsd}{0.000}
\pndef{e14/finetune-cifar100-10t-alr0.0003/uniform/adamw0.05/shared/probe}{92.6}
\pndef{e14/finetune-cifar100-10t-alr0.0003/uniform/adamw0.05/shared/probeend}{95.8}
\pndef{e14/finetune-cifar100-10t-alr0.0003/uniform/adamw0.05/shared/probeendsd}{0.1}
\pndef{e14/finetune-cifar100-10t-alr0.0003/uniform/adamw0.05/shared/probefinal}{92.1}
\pndef{e14/finetune-cifar100-10t-alr0.0003/uniform/adamw0.05/shared/probefinalsd}{0.2}
\pndef{e14/finetune-cifar100-10t-alr0.0003/uniform/adamw0.05/shared/probesd}{0.2}
\pndef{e14/finetune-cifar100-10t-alr0.0003/uniform/adamw0.05/shared/rec}{71.7}
\pndef{e14/finetune-cifar100-10t-alr0.0003/uniform/adamw0.05/shared/recsd}{1.4}
\pndef{e14/finetune-cifar100-10t-alr0.0003/uniform/adamw0.05/shared/restored}{73.8}
\pndef{e14/finetune-cifar100-10t-alr0.0003/uniform/adamw0.05/shared/restoredsd}{0.6}
\pndef{e14/finetune-cifar100-10t-alr0.0003/uniform/adamw0.05/shared/startnorm}{0.990}
\pndef{e14/finetune-cifar100-10t-alr0.0003/uniform/adamw0.05/shared/startnormsd}{0.000}
\pndef{e14/finetune-cifar100-10t-alr0.0003/uniform/adamw0.05/shared/til}{76.0}
\pndef{e14/finetune-cifar100-10t-alr0.0003/uniform/adamw0.05/shared/tilsd}{0.6}
\pndef{e14/finetune-cifar100-10t-alr0.0003/uniform/adamw0.05/shared/val}{76.4}
\pndef{e14/finetune-cifar100-10t-alr0.0003/uniform/adamw0.05/shared/valsd}{1.2}
\pndef{e14/finetune-cifar100-10t-alr3e-05/er/adaml21e-4/shared/acc}{95.9}
\pndef{e14/finetune-cifar100-10t-alr3e-05/er/adaml21e-4/shared/accsd}{0.2}
\pndef{e14/finetune-cifar100-10t-alr3e-05/er/adaml21e-4/shared/cil}{65.0}
\pndef{e14/finetune-cifar100-10t-alr3e-05/er/adaml21e-4/shared/cilsd}{0.5}
\pndef{e14/finetune-cifar100-10t-alr3e-05/er/adaml21e-4/shared/end}{95.6}
\pndef{e14/finetune-cifar100-10t-alr3e-05/er/adaml21e-4/shared/endsd}{0.3}
\pndef{e14/finetune-cifar100-10t-alr3e-05/er/adaml21e-4/shared/erasure}{-0.3}
\pndef{e14/finetune-cifar100-10t-alr3e-05/er/adaml21e-4/shared/erasurepair/ci}{[$-$0.9, $+$0.3]}
\pndef{e14/finetune-cifar100-10t-alr3e-05/er/adaml21e-4/shared/erasurepair/diff}{$-$0.3}
\pndef{e14/finetune-cifar100-10t-alr3e-05/er/adaml21e-4/shared/erasurepair/hw}{0.6}
\pndef{e14/finetune-cifar100-10t-alr3e-05/er/adaml21e-4/shared/erasurepair/n}{3}
\pndef{e14/finetune-cifar100-10t-alr3e-05/er/adaml21e-4/shared/erasurepair/p}{0.204}
\pndef{e14/finetune-cifar100-10t-alr3e-05/er/adaml21e-4/shared/erasurepair/wins}{0/3}
\pndef{e14/finetune-cifar100-10t-alr3e-05/er/adaml21e-4/shared/erasuresd}{0.2}
\pndef{e14/finetune-cifar100-10t-alr3e-05/er/adaml21e-4/shared/floss}{1.2}
\pndef{e14/finetune-cifar100-10t-alr3e-05/er/adaml21e-4/shared/flosssd}{0.1}
\pndef{e14/finetune-cifar100-10t-alr3e-05/er/adaml21e-4/shared/misfit}{1.5}
\pndef{e14/finetune-cifar100-10t-alr3e-05/er/adaml21e-4/shared/misfitsd}{0.1}
\pndef{e14/finetune-cifar100-10t-alr3e-05/er/adaml21e-4/shared/n}{3}
\pndef{e14/finetune-cifar100-10t-alr3e-05/er/adaml21e-4/shared/norm}{1.252}
\pndef{e14/finetune-cifar100-10t-alr3e-05/er/adaml21e-4/shared/normsd}{0.005}
\pndef{e14/finetune-cifar100-10t-alr3e-05/er/adaml21e-4/shared/probe}{97.0}
\pndef{e14/finetune-cifar100-10t-alr3e-05/er/adaml21e-4/shared/probeend}{98.0}
\pndef{e14/finetune-cifar100-10t-alr3e-05/er/adaml21e-4/shared/probeendsd}{0.1}
\pndef{e14/finetune-cifar100-10t-alr3e-05/er/adaml21e-4/shared/probefinal}{96.8}
\pndef{e14/finetune-cifar100-10t-alr3e-05/er/adaml21e-4/shared/probefinalsd}{0.1}
\pndef{e14/finetune-cifar100-10t-alr3e-05/er/adaml21e-4/shared/probesd}{0.1}
\pndef{e14/finetune-cifar100-10t-alr3e-05/er/adaml21e-4/shared/rec}{4.5}
\pndef{e14/finetune-cifar100-10t-alr3e-05/er/adaml21e-4/shared/recsd}{0.6}
\pndef{e14/finetune-cifar100-10t-alr3e-05/er/adaml21e-4/shared/restored}{95.3}
\pndef{e14/finetune-cifar100-10t-alr3e-05/er/adaml21e-4/shared/restoredsd}{0.1}
\pndef{e14/finetune-cifar100-10t-alr3e-05/er/adaml21e-4/shared/startnorm}{0.427}
\pndef{e14/finetune-cifar100-10t-alr3e-05/er/adaml21e-4/shared/startnormsd}{0.002}
\pndef{e14/finetune-cifar100-10t-alr3e-05/er/adaml21e-4/shared/til}{95.9}
\pndef{e14/finetune-cifar100-10t-alr3e-05/er/adaml21e-4/shared/tilsd}{0.2}
\pndef{e14/finetune-cifar100-10t-alr3e-05/er/adaml21e-4/shared/val}{96.1}
\pndef{e14/finetune-cifar100-10t-alr3e-05/er/adaml21e-4/shared/valsd}{0.6}
\pndef{e14/finetune-cifar100-10t-alr3e-05/er/adamw0.05/shared/acc}{97.3}
\pndef{e14/finetune-cifar100-10t-alr3e-05/er/adamw0.05/shared/accsd}{0.1}
\pndef{e14/finetune-cifar100-10t-alr3e-05/er/adamw0.05/shared/cil}{75.5}
\pndef{e14/finetune-cifar100-10t-alr3e-05/er/adamw0.05/shared/cilsd}{0.6}
\pndef{e14/finetune-cifar100-10t-alr3e-05/er/adamw0.05/shared/end}{97.1}
\pndef{e14/finetune-cifar100-10t-alr3e-05/er/adamw0.05/shared/endsd}{0.1}
\pndef{e14/finetune-cifar100-10t-alr3e-05/er/adamw0.05/shared/erasure}{-0.2}
\pndef{e14/finetune-cifar100-10t-alr3e-05/er/adamw0.05/shared/erasurepair/ci}{[$-$0.3, $-$0.1]}
\pndef{e14/finetune-cifar100-10t-alr3e-05/er/adamw0.05/shared/erasurepair/diff}{$-$0.2}
\pndef{e14/finetune-cifar100-10t-alr3e-05/er/adamw0.05/shared/erasurepair/hw}{0.1}
\pndef{e14/finetune-cifar100-10t-alr3e-05/er/adamw0.05/shared/erasurepair/n}{3}
\pndef{e14/finetune-cifar100-10t-alr3e-05/er/adamw0.05/shared/erasurepair/p}{0.014}
\pndef{e14/finetune-cifar100-10t-alr3e-05/er/adamw0.05/shared/erasurepair/wins}{0/3}
\pndef{e14/finetune-cifar100-10t-alr3e-05/er/adamw0.05/shared/erasuresd}{0.0}
\pndef{e14/finetune-cifar100-10t-alr3e-05/er/adamw0.05/shared/floss}{0.5}
\pndef{e14/finetune-cifar100-10t-alr3e-05/er/adamw0.05/shared/flosssd}{0.1}
\pndef{e14/finetune-cifar100-10t-alr3e-05/er/adamw0.05/shared/misfit}{0.8}
\pndef{e14/finetune-cifar100-10t-alr3e-05/er/adamw0.05/shared/misfitsd}{0.1}
\pndef{e14/finetune-cifar100-10t-alr3e-05/er/adamw0.05/shared/n}{3}
\pndef{e14/finetune-cifar100-10t-alr3e-05/er/adamw0.05/shared/norm}{1.073}
\pndef{e14/finetune-cifar100-10t-alr3e-05/er/adamw0.05/shared/normsd}{0.001}
\pndef{e14/finetune-cifar100-10t-alr3e-05/er/adamw0.05/shared/probe}{97.8}
\pndef{e14/finetune-cifar100-10t-alr3e-05/er/adamw0.05/shared/probeend}{98.2}
\pndef{e14/finetune-cifar100-10t-alr3e-05/er/adamw0.05/shared/probeendsd}{0.0}
\pndef{e14/finetune-cifar100-10t-alr3e-05/er/adamw0.05/shared/probefinal}{97.7}
\pndef{e14/finetune-cifar100-10t-alr3e-05/er/adamw0.05/shared/probefinalsd}{0.1}
\pndef{e14/finetune-cifar100-10t-alr3e-05/er/adamw0.05/shared/probesd}{0.1}
\pndef{e14/finetune-cifar100-10t-alr3e-05/er/adamw0.05/shared/rec}{17.6}
\pndef{e14/finetune-cifar100-10t-alr3e-05/er/adamw0.05/shared/recsd}{0.2}
\pndef{e14/finetune-cifar100-10t-alr3e-05/er/adamw0.05/shared/restored}{96.9}
\pndef{e14/finetune-cifar100-10t-alr3e-05/er/adamw0.05/shared/restoredsd}{0.1}
\pndef{e14/finetune-cifar100-10t-alr3e-05/er/adamw0.05/shared/startnorm}{0.999}
\pndef{e14/finetune-cifar100-10t-alr3e-05/er/adamw0.05/shared/startnormsd}{0.000}
\pndef{e14/finetune-cifar100-10t-alr3e-05/er/adamw0.05/shared/til}{97.3}
\pndef{e14/finetune-cifar100-10t-alr3e-05/er/adamw0.05/shared/tilsd}{0.1}
\pndef{e14/finetune-cifar100-10t-alr3e-05/er/adamw0.05/shared/val}{97.1}
\pndef{e14/finetune-cifar100-10t-alr3e-05/er/adamw0.05/shared/valsd}{0.3}
\pndef{e14/finetune-cifar100-10t-alr3e-05/uniform/adaml21e-4/shared/acc}{38.1}
\pndef{e14/finetune-cifar100-10t-alr3e-05/uniform/adaml21e-4/shared/accsd}{3.5}
\pndef{e14/finetune-cifar100-10t-alr3e-05/uniform/adaml21e-4/shared/cil}{10.1}
\pndef{e14/finetune-cifar100-10t-alr3e-05/uniform/adaml21e-4/shared/cilsd}{0.2}
\pndef{e14/finetune-cifar100-10t-alr3e-05/uniform/adaml21e-4/shared/end}{31.4}
\pndef{e14/finetune-cifar100-10t-alr3e-05/uniform/adaml21e-4/shared/endsd}{3.8}
\pndef{e14/finetune-cifar100-10t-alr3e-05/uniform/adaml21e-4/shared/erasure}{4.6}
\pndef{e14/finetune-cifar100-10t-alr3e-05/uniform/adaml21e-4/shared/erasurepair/ci}{[$-$1.9, $+$11.1]}
\pndef{e14/finetune-cifar100-10t-alr3e-05/uniform/adaml21e-4/shared/erasurepair/diff}{$+$4.6}
\pndef{e14/finetune-cifar100-10t-alr3e-05/uniform/adaml21e-4/shared/erasurepair/hw}{6.5}
\pndef{e14/finetune-cifar100-10t-alr3e-05/uniform/adaml21e-4/shared/erasurepair/n}{3}
\pndef{e14/finetune-cifar100-10t-alr3e-05/uniform/adaml21e-4/shared/erasurepair/p}{0.093}
\pndef{e14/finetune-cifar100-10t-alr3e-05/uniform/adaml21e-4/shared/erasurepair/wins}{3/3}
\pndef{e14/finetune-cifar100-10t-alr3e-05/uniform/adaml21e-4/shared/erasuresd}{2.6}
\pndef{e14/finetune-cifar100-10t-alr3e-05/uniform/adaml21e-4/shared/floss}{4.8}
\pndef{e14/finetune-cifar100-10t-alr3e-05/uniform/adaml21e-4/shared/flosssd}{0.3}
\pndef{e14/finetune-cifar100-10t-alr3e-05/uniform/adaml21e-4/shared/misfit}{56.8}
\pndef{e14/finetune-cifar100-10t-alr3e-05/uniform/adaml21e-4/shared/misfitsd}{4.0}
\pndef{e14/finetune-cifar100-10t-alr3e-05/uniform/adaml21e-4/shared/n}{3}
\pndef{e14/finetune-cifar100-10t-alr3e-05/uniform/adaml21e-4/shared/norm}{0.354}
\pndef{e14/finetune-cifar100-10t-alr3e-05/uniform/adaml21e-4/shared/normsd}{0.003}
\pndef{e14/finetune-cifar100-10t-alr3e-05/uniform/adaml21e-4/shared/probe}{93.4}
\pndef{e14/finetune-cifar100-10t-alr3e-05/uniform/adaml21e-4/shared/probeend}{97.6}
\pndef{e14/finetune-cifar100-10t-alr3e-05/uniform/adaml21e-4/shared/probeendsd}{0.2}
\pndef{e14/finetune-cifar100-10t-alr3e-05/uniform/adaml21e-4/shared/probefinal}{92.8}
\pndef{e14/finetune-cifar100-10t-alr3e-05/uniform/adaml21e-4/shared/probefinalsd}{0.2}
\pndef{e14/finetune-cifar100-10t-alr3e-05/uniform/adaml21e-4/shared/probesd}{0.1}
\pndef{e14/finetune-cifar100-10t-alr3e-05/uniform/adaml21e-4/shared/rec}{99.3}
\pndef{e14/finetune-cifar100-10t-alr3e-05/uniform/adaml21e-4/shared/recsd}{0.5}
\pndef{e14/finetune-cifar100-10t-alr3e-05/uniform/adaml21e-4/shared/restored}{36.0}
\pndef{e14/finetune-cifar100-10t-alr3e-05/uniform/adaml21e-4/shared/restoredsd}{3.9}
\pndef{e14/finetune-cifar100-10t-alr3e-05/uniform/adaml21e-4/shared/startnorm}{0.427}
\pndef{e14/finetune-cifar100-10t-alr3e-05/uniform/adaml21e-4/shared/startnormsd}{0.002}
\pndef{e14/finetune-cifar100-10t-alr3e-05/uniform/adaml21e-4/shared/til}{38.1}
\pndef{e14/finetune-cifar100-10t-alr3e-05/uniform/adaml21e-4/shared/tilsd}{3.5}
\pndef{e14/finetune-cifar100-10t-alr3e-05/uniform/adaml21e-4/shared/val}{38.0}
\pndef{e14/finetune-cifar100-10t-alr3e-05/uniform/adaml21e-4/shared/valsd}{2.8}
\pndef{e14/finetune-cifar100-10t-alr3e-05/uniform/adamw0.05/shared/acc}{87.1}
\pndef{e14/finetune-cifar100-10t-alr3e-05/uniform/adamw0.05/shared/accsd}{1.9}
\pndef{e14/finetune-cifar100-10t-alr3e-05/uniform/adamw0.05/shared/cil}{35.8}
\pndef{e14/finetune-cifar100-10t-alr3e-05/uniform/adamw0.05/shared/cilsd}{2.9}
\pndef{e14/finetune-cifar100-10t-alr3e-05/uniform/adamw0.05/shared/end}{85.7}
\pndef{e14/finetune-cifar100-10t-alr3e-05/uniform/adamw0.05/shared/endsd}{2.2}
\pndef{e14/finetune-cifar100-10t-alr3e-05/uniform/adamw0.05/shared/erasure}{0.0}
\pndef{e14/finetune-cifar100-10t-alr3e-05/uniform/adamw0.05/shared/erasurepair/ci}{[0.0, 0.0]}
\pndef{e14/finetune-cifar100-10t-alr3e-05/uniform/adamw0.05/shared/erasurepair/diff}{0.0}
\pndef{e14/finetune-cifar100-10t-alr3e-05/uniform/adamw0.05/shared/erasurepair/hw}{0.0}
\pndef{e14/finetune-cifar100-10t-alr3e-05/uniform/adamw0.05/shared/erasurepair/n}{3}
\pndef{e14/finetune-cifar100-10t-alr3e-05/uniform/adamw0.05/shared/erasurepair/p}{--}
\pndef{e14/finetune-cifar100-10t-alr3e-05/uniform/adamw0.05/shared/erasurepair/wins}{0/3}
\pndef{e14/finetune-cifar100-10t-alr3e-05/uniform/adamw0.05/shared/erasuresd}{0.0}
\pndef{e14/finetune-cifar100-10t-alr3e-05/uniform/adamw0.05/shared/floss}{1.6}
\pndef{e14/finetune-cifar100-10t-alr3e-05/uniform/adamw0.05/shared/flosssd}{0.2}
\pndef{e14/finetune-cifar100-10t-alr3e-05/uniform/adamw0.05/shared/misfit}{10.9}
\pndef{e14/finetune-cifar100-10t-alr3e-05/uniform/adamw0.05/shared/misfitsd}{2.0}
\pndef{e14/finetune-cifar100-10t-alr3e-05/uniform/adamw0.05/shared/n}{3}
\pndef{e14/finetune-cifar100-10t-alr3e-05/uniform/adamw0.05/shared/norm}{0.999}
\pndef{e14/finetune-cifar100-10t-alr3e-05/uniform/adamw0.05/shared/normsd}{0.000}
\pndef{e14/finetune-cifar100-10t-alr3e-05/uniform/adamw0.05/shared/probe}{96.9}
\pndef{e14/finetune-cifar100-10t-alr3e-05/uniform/adamw0.05/shared/probeend}{98.2}
\pndef{e14/finetune-cifar100-10t-alr3e-05/uniform/adamw0.05/shared/probeendsd}{0.1}
\pndef{e14/finetune-cifar100-10t-alr3e-05/uniform/adamw0.05/shared/probefinal}{96.6}
\pndef{e14/finetune-cifar100-10t-alr3e-05/uniform/adamw0.05/shared/probefinalsd}{0.1}
\pndef{e14/finetune-cifar100-10t-alr3e-05/uniform/adamw0.05/shared/probesd}{0.1}
\pndef{e14/finetune-cifar100-10t-alr3e-05/uniform/adamw0.05/shared/rec}{55.5}
\pndef{e14/finetune-cifar100-10t-alr3e-05/uniform/adamw0.05/shared/recsd}{0.7}
\pndef{e14/finetune-cifar100-10t-alr3e-05/uniform/adamw0.05/shared/restored}{85.7}
\pndef{e14/finetune-cifar100-10t-alr3e-05/uniform/adamw0.05/shared/restoredsd}{2.2}
\pndef{e14/finetune-cifar100-10t-alr3e-05/uniform/adamw0.05/shared/startnorm}{0.999}
\pndef{e14/finetune-cifar100-10t-alr3e-05/uniform/adamw0.05/shared/startnormsd}{0.000}
\pndef{e14/finetune-cifar100-10t-alr3e-05/uniform/adamw0.05/shared/til}{87.1}
\pndef{e14/finetune-cifar100-10t-alr3e-05/uniform/adamw0.05/shared/tilsd}{1.9}
\pndef{e14/finetune-cifar100-10t-alr3e-05/uniform/adamw0.05/shared/val}{86.8}
\pndef{e14/finetune-cifar100-10t-alr3e-05/uniform/adamw0.05/shared/valsd}{1.7}
\pndef{e14/finetune-cifar100-10t-cil/er/adam0/shared/acc}{76.9}
\pndef{e14/finetune-cifar100-10t-cil/er/adam0/shared/accsd}{0.3}
\pndef{e14/finetune-cifar100-10t-cil/er/adam0/shared/cil}{76.9}
\pndef{e14/finetune-cifar100-10t-cil/er/adam0/shared/cilsd}{0.3}
\pndef{e14/finetune-cifar100-10t-cil/er/adam0/shared/end}{96.1}
\pndef{e14/finetune-cifar100-10t-cil/er/adam0/shared/endsd}{0.1}
\pndef{e14/finetune-cifar100-10t-cil/er/adam0/shared/erasure}{-0.1}
\pndef{e14/finetune-cifar100-10t-cil/er/adam0/shared/erasurepair/ci}{[$-$0.3, $+$0.1]}
\pndef{e14/finetune-cifar100-10t-cil/er/adam0/shared/erasurepair/diff}{$-$0.1}
\pndef{e14/finetune-cifar100-10t-cil/er/adam0/shared/erasurepair/hw}{0.2}
\pndef{e14/finetune-cifar100-10t-cil/er/adam0/shared/erasurepair/n}{3}
\pndef{e14/finetune-cifar100-10t-cil/er/adam0/shared/erasurepair/p}{0.202}
\pndef{e14/finetune-cifar100-10t-cil/er/adam0/shared/erasurepair/wins}{1/3}
\pndef{e14/finetune-cifar100-10t-cil/er/adam0/shared/erasuresd}{0.1}
\pndef{e14/finetune-cifar100-10t-cil/er/adam0/shared/floss}{0.9}
\pndef{e14/finetune-cifar100-10t-cil/er/adam0/shared/flosssd}{0.3}
\pndef{e14/finetune-cifar100-10t-cil/er/adam0/shared/misfit}{1.1}
\pndef{e14/finetune-cifar100-10t-cil/er/adam0/shared/misfitsd}{0.2}
\pndef{e14/finetune-cifar100-10t-cil/er/adam0/shared/n}{3}
\pndef{e14/finetune-cifar100-10t-cil/er/adam0/shared/norm}{1.095}
\pndef{e14/finetune-cifar100-10t-cil/er/adam0/shared/normsd}{0.001}
\pndef{e14/finetune-cifar100-10t-cil/er/adam0/shared/probe}{97.3}
\pndef{e14/finetune-cifar100-10t-cil/er/adam0/shared/probeend}{98.0}
\pndef{e14/finetune-cifar100-10t-cil/er/adam0/shared/probeendsd}{0.3}
\pndef{e14/finetune-cifar100-10t-cil/er/adam0/shared/probefinal}{97.1}
\pndef{e14/finetune-cifar100-10t-cil/er/adam0/shared/probefinalsd}{0.2}
\pndef{e14/finetune-cifar100-10t-cil/er/adam0/shared/probesd}{0.1}
\pndef{e14/finetune-cifar100-10t-cil/er/adam0/shared/rec}{25.0}
\pndef{e14/finetune-cifar100-10t-cil/er/adam0/shared/recsd}{1.4}
\pndef{e14/finetune-cifar100-10t-cil/er/adam0/shared/restored}{96.0}
\pndef{e14/finetune-cifar100-10t-cil/er/adam0/shared/restoredsd}{0.1}
\pndef{e14/finetune-cifar100-10t-cil/er/adam0/shared/startnorm}{1.000}
\pndef{e14/finetune-cifar100-10t-cil/er/adam0/shared/startnormsd}{0.000}
\pndef{e14/finetune-cifar100-10t-cil/er/adam0/shared/til}{96.4}
\pndef{e14/finetune-cifar100-10t-cil/er/adam0/shared/tilsd}{0.1}
\pndef{e14/finetune-cifar100-10t-cil/er/adam0/shared/val}{77.2}
\pndef{e14/finetune-cifar100-10t-cil/er/adam0/shared/valsd}{0.7}
\pndef{e14/finetune-cifar100-10t-cil/er/adam0/shared_reinit/acc}{75.5}
\pndef{e14/finetune-cifar100-10t-cil/er/adam0/shared_reinit/accsd}{0.4}
\pndef{e14/finetune-cifar100-10t-cil/er/adam0/shared_reinit/cil}{75.5}
\pndef{e14/finetune-cifar100-10t-cil/er/adam0/shared_reinit/cilsd}{0.4}
\pndef{e14/finetune-cifar100-10t-cil/er/adam0/shared_reinit/end}{93.1}
\pndef{e14/finetune-cifar100-10t-cil/er/adam0/shared_reinit/endsd}{0.3}
\pndef{e14/finetune-cifar100-10t-cil/er/adam0/shared_reinit/erasure}{-14.4}
\pndef{e14/finetune-cifar100-10t-cil/er/adam0/shared_reinit/erasurepair/ci}{[$-$15.2, $-$13.7]}
\pndef{e14/finetune-cifar100-10t-cil/er/adam0/shared_reinit/erasurepair/diff}{$-$14.4}
\pndef{e14/finetune-cifar100-10t-cil/er/adam0/shared_reinit/erasurepair/hw}{0.7}
\pndef{e14/finetune-cifar100-10t-cil/er/adam0/shared_reinit/erasurepair/n}{3}
\pndef{e14/finetune-cifar100-10t-cil/er/adam0/shared_reinit/erasurepair/p}{$<$0.001}
\pndef{e14/finetune-cifar100-10t-cil/er/adam0/shared_reinit/erasurepair/wins}{0/3}
\pndef{e14/finetune-cifar100-10t-cil/er/adam0/shared_reinit/erasuresd}{0.3}
\pndef{e14/finetune-cifar100-10t-cil/er/adam0/shared_reinit/floss}{1.1}
\pndef{e14/finetune-cifar100-10t-cil/er/adam0/shared_reinit/flosssd}{0.2}
\pndef{e14/finetune-cifar100-10t-cil/er/adam0/shared_reinit/misfit}{18.1}
\pndef{e14/finetune-cifar100-10t-cil/er/adam0/shared_reinit/misfitsd}{0.5}
\pndef{e14/finetune-cifar100-10t-cil/er/adam0/shared_reinit/n}{3}
\pndef{e14/finetune-cifar100-10t-cil/er/adam0/shared_reinit/norm}{1.107}
\pndef{e14/finetune-cifar100-10t-cil/er/adam0/shared_reinit/normsd}{0.008}
\pndef{e14/finetune-cifar100-10t-cil/er/adam0/shared_reinit/probe}{97.0}
\pndef{e14/finetune-cifar100-10t-cil/er/adam0/shared_reinit/probeend}{97.9}
\pndef{e14/finetune-cifar100-10t-cil/er/adam0/shared_reinit/probeendsd}{0.1}
\pndef{e14/finetune-cifar100-10t-cil/er/adam0/shared_reinit/probefinal}{96.8}
\pndef{e14/finetune-cifar100-10t-cil/er/adam0/shared_reinit/probefinalsd}{0.1}
\pndef{e14/finetune-cifar100-10t-cil/er/adam0/shared_reinit/probesd}{0.1}
\pndef{e14/finetune-cifar100-10t-cil/er/adam0/shared_reinit/rec}{26.6}
\pndef{e14/finetune-cifar100-10t-cil/er/adam0/shared_reinit/recsd}{0.8}
\pndef{e14/finetune-cifar100-10t-cil/er/adam0/shared_reinit/restored}{78.7}
\pndef{e14/finetune-cifar100-10t-cil/er/adam0/shared_reinit/restoredsd}{0.6}
\pndef{e14/finetune-cifar100-10t-cil/er/adam0/shared_reinit/startnorm}{1.000}
\pndef{e14/finetune-cifar100-10t-cil/er/adam0/shared_reinit/startnormsd}{0.000}
\pndef{e14/finetune-cifar100-10t-cil/er/adam0/shared_reinit/til}{93.7}
\pndef{e14/finetune-cifar100-10t-cil/er/adam0/shared_reinit/tilsd}{0.3}
\pndef{e14/finetune-cifar100-10t-cil/er/adam0/shared_reinit/val}{75.6}
\pndef{e14/finetune-cifar100-10t-cil/er/adam0/shared_reinit/valsd}{0.3}
\pndef{e14/finetune-cifar100-10t-cil/er/adaml21e-4/shared/acc}{71.5}
\pndef{e14/finetune-cifar100-10t-cil/er/adaml21e-4/shared/accsd}{0.7}
\pndef{e14/finetune-cifar100-10t-cil/er/adaml21e-4/shared/cil}{71.5}
\pndef{e14/finetune-cifar100-10t-cil/er/adaml21e-4/shared/cilsd}{0.7}
\pndef{e14/finetune-cifar100-10t-cil/er/adaml21e-4/shared/end}{95.5}
\pndef{e14/finetune-cifar100-10t-cil/er/adaml21e-4/shared/endsd}{0.1}
\pndef{e14/finetune-cifar100-10t-cil/er/adaml21e-4/shared/erasure}{-0.1}
\pndef{e14/finetune-cifar100-10t-cil/er/adaml21e-4/shared/erasurepair/ci}{[$-$0.5, $+$0.4]}
\pndef{e14/finetune-cifar100-10t-cil/er/adaml21e-4/shared/erasurepair/diff}{$-$0.1}
\pndef{e14/finetune-cifar100-10t-cil/er/adaml21e-4/shared/erasurepair/hw}{0.4}
\pndef{e14/finetune-cifar100-10t-cil/er/adaml21e-4/shared/erasurepair/n}{3}
\pndef{e14/finetune-cifar100-10t-cil/er/adaml21e-4/shared/erasurepair/p}{0.568}
\pndef{e14/finetune-cifar100-10t-cil/er/adaml21e-4/shared/erasurepair/wins}{2/3}
\pndef{e14/finetune-cifar100-10t-cil/er/adaml21e-4/shared/erasuresd}{0.2}
\pndef{e14/finetune-cifar100-10t-cil/er/adaml21e-4/shared/floss}{1.3}
\pndef{e14/finetune-cifar100-10t-cil/er/adaml21e-4/shared/flosssd}{0.1}
\pndef{e14/finetune-cifar100-10t-cil/er/adaml21e-4/shared/misfit}{1.0}
\pndef{e14/finetune-cifar100-10t-cil/er/adaml21e-4/shared/misfitsd}{0.2}
\pndef{e14/finetune-cifar100-10t-cil/er/adaml21e-4/shared/n}{3}
\pndef{e14/finetune-cifar100-10t-cil/er/adaml21e-4/shared/norm}{1.884}
\pndef{e14/finetune-cifar100-10t-cil/er/adaml21e-4/shared/normsd}{0.014}
\pndef{e14/finetune-cifar100-10t-cil/er/adaml21e-4/shared/probe}{96.6}
\pndef{e14/finetune-cifar100-10t-cil/er/adaml21e-4/shared/probeend}{97.7}
\pndef{e14/finetune-cifar100-10t-cil/er/adaml21e-4/shared/probeendsd}{0.1}
\pndef{e14/finetune-cifar100-10t-cil/er/adaml21e-4/shared/probefinal}{96.4}
\pndef{e14/finetune-cifar100-10t-cil/er/adaml21e-4/shared/probefinalsd}{0.1}
\pndef{e14/finetune-cifar100-10t-cil/er/adaml21e-4/shared/probesd}{0.1}
\pndef{e14/finetune-cifar100-10t-cil/er/adaml21e-4/shared/rec}{30.9}
\pndef{e14/finetune-cifar100-10t-cil/er/adaml21e-4/shared/recsd}{1.3}
\pndef{e14/finetune-cifar100-10t-cil/er/adaml21e-4/shared/restored}{95.5}
\pndef{e14/finetune-cifar100-10t-cil/er/adaml21e-4/shared/restoredsd}{0.1}
\pndef{e14/finetune-cifar100-10t-cil/er/adaml21e-4/shared/startnorm}{0.116}
\pndef{e14/finetune-cifar100-10t-cil/er/adaml21e-4/shared/startnormsd}{0.000}
\pndef{e14/finetune-cifar100-10t-cil/er/adaml21e-4/shared/til}{95.8}
\pndef{e14/finetune-cifar100-10t-cil/er/adaml21e-4/shared/tilsd}{0.1}
\pndef{e14/finetune-cifar100-10t-cil/er/adaml21e-4/shared/val}{71.9}
\pndef{e14/finetune-cifar100-10t-cil/er/adaml21e-4/shared/valsd}{0.6}
\pndef{e14/finetune-cifar100-10t-cil/er/adaml21e-4/shared_reinit/acc}{73.6}
\pndef{e14/finetune-cifar100-10t-cil/er/adaml21e-4/shared_reinit/accsd}{0.6}
\pndef{e14/finetune-cifar100-10t-cil/er/adaml21e-4/shared_reinit/cil}{73.6}
\pndef{e14/finetune-cifar100-10t-cil/er/adaml21e-4/shared_reinit/cilsd}{0.6}
\pndef{e14/finetune-cifar100-10t-cil/er/adaml21e-4/shared_reinit/end}{92.4}
\pndef{e14/finetune-cifar100-10t-cil/er/adaml21e-4/shared_reinit/endsd}{0.7}
\pndef{e14/finetune-cifar100-10t-cil/er/adaml21e-4/shared_reinit/erasure}{-16.5}
\pndef{e14/finetune-cifar100-10t-cil/er/adaml21e-4/shared_reinit/erasurepair/ci}{[$-$16.9, $-$16.0]}
\pndef{e14/finetune-cifar100-10t-cil/er/adaml21e-4/shared_reinit/erasurepair/diff}{$-$16.5}
\pndef{e14/finetune-cifar100-10t-cil/er/adaml21e-4/shared_reinit/erasurepair/hw}{0.4}
\pndef{e14/finetune-cifar100-10t-cil/er/adaml21e-4/shared_reinit/erasurepair/n}{3}
\pndef{e14/finetune-cifar100-10t-cil/er/adaml21e-4/shared_reinit/erasurepair/p}{$<$0.001}
\pndef{e14/finetune-cifar100-10t-cil/er/adaml21e-4/shared_reinit/erasurepair/wins}{0/3}
\pndef{e14/finetune-cifar100-10t-cil/er/adaml21e-4/shared_reinit/erasuresd}{0.2}
\pndef{e14/finetune-cifar100-10t-cil/er/adaml21e-4/shared_reinit/floss}{1.2}
\pndef{e14/finetune-cifar100-10t-cil/er/adaml21e-4/shared_reinit/flosssd}{0.3}
\pndef{e14/finetune-cifar100-10t-cil/er/adaml21e-4/shared_reinit/misfit}{20.7}
\pndef{e14/finetune-cifar100-10t-cil/er/adaml21e-4/shared_reinit/misfitsd}{0.6}
\pndef{e14/finetune-cifar100-10t-cil/er/adaml21e-4/shared_reinit/n}{3}
\pndef{e14/finetune-cifar100-10t-cil/er/adaml21e-4/shared_reinit/norm}{1.090}
\pndef{e14/finetune-cifar100-10t-cil/er/adaml21e-4/shared_reinit/normsd}{0.006}
\pndef{e14/finetune-cifar100-10t-cil/er/adaml21e-4/shared_reinit/probe}{96.9}
\pndef{e14/finetune-cifar100-10t-cil/er/adaml21e-4/shared_reinit/probeend}{97.8}
\pndef{e14/finetune-cifar100-10t-cil/er/adaml21e-4/shared_reinit/probeendsd}{0.2}
\pndef{e14/finetune-cifar100-10t-cil/er/adaml21e-4/shared_reinit/probefinal}{96.6}
\pndef{e14/finetune-cifar100-10t-cil/er/adaml21e-4/shared_reinit/probefinalsd}{0.1}
\pndef{e14/finetune-cifar100-10t-cil/er/adaml21e-4/shared_reinit/probesd}{0.1}
\pndef{e14/finetune-cifar100-10t-cil/er/adaml21e-4/shared_reinit/rec}{28.2}
\pndef{e14/finetune-cifar100-10t-cil/er/adaml21e-4/shared_reinit/recsd}{0.7}
\pndef{e14/finetune-cifar100-10t-cil/er/adaml21e-4/shared_reinit/restored}{75.9}
\pndef{e14/finetune-cifar100-10t-cil/er/adaml21e-4/shared_reinit/restoredsd}{0.6}
\pndef{e14/finetune-cifar100-10t-cil/er/adaml21e-4/shared_reinit/startnorm}{0.116}
\pndef{e14/finetune-cifar100-10t-cil/er/adaml21e-4/shared_reinit/startnormsd}{0.000}
\pndef{e14/finetune-cifar100-10t-cil/er/adaml21e-4/shared_reinit/til}{93.0}
\pndef{e14/finetune-cifar100-10t-cil/er/adaml21e-4/shared_reinit/tilsd}{0.6}
\pndef{e14/finetune-cifar100-10t-cil/er/adaml21e-4/shared_reinit/val}{73.2}
\pndef{e14/finetune-cifar100-10t-cil/er/adaml21e-4/shared_reinit/valsd}{0.7}
\pndef{e14/finetune-cifar100-10t-cil/er/adamw0.05/shared/acc}{76.6}
\pndef{e14/finetune-cifar100-10t-cil/er/adamw0.05/shared/accsd}{0.4}
\pndef{e14/finetune-cifar100-10t-cil/er/adamw0.05/shared/cil}{76.6}
\pndef{e14/finetune-cifar100-10t-cil/er/adamw0.05/shared/cilsd}{0.4}
\pndef{e14/finetune-cifar100-10t-cil/er/adamw0.05/shared/end}{96.1}
\pndef{e14/finetune-cifar100-10t-cil/er/adamw0.05/shared/endsd}{0.1}
\pndef{e14/finetune-cifar100-10t-cil/er/adamw0.05/shared/erasure}{-0.2}
\pndef{e14/finetune-cifar100-10t-cil/er/adamw0.05/shared/erasurepair/ci}{[$-$0.3, 0.0]}
\pndef{e14/finetune-cifar100-10t-cil/er/adamw0.05/shared/erasurepair/diff}{$-$0.2}
\pndef{e14/finetune-cifar100-10t-cil/er/adamw0.05/shared/erasurepair/hw}{0.2}
\pndef{e14/finetune-cifar100-10t-cil/er/adamw0.05/shared/erasurepair/n}{3}
\pndef{e14/finetune-cifar100-10t-cil/er/adamw0.05/shared/erasurepair/p}{0.043}
\pndef{e14/finetune-cifar100-10t-cil/er/adamw0.05/shared/erasurepair/wins}{0/3}
\pndef{e14/finetune-cifar100-10t-cil/er/adamw0.05/shared/erasuresd}{0.1}
\pndef{e14/finetune-cifar100-10t-cil/er/adamw0.05/shared/floss}{0.8}
\pndef{e14/finetune-cifar100-10t-cil/er/adamw0.05/shared/flosssd}{0.2}
\pndef{e14/finetune-cifar100-10t-cil/er/adamw0.05/shared/misfit}{1.4}
\pndef{e14/finetune-cifar100-10t-cil/er/adamw0.05/shared/misfitsd}{0.1}
\pndef{e14/finetune-cifar100-10t-cil/er/adamw0.05/shared/n}{3}
\pndef{e14/finetune-cifar100-10t-cil/er/adamw0.05/shared/norm}{1.094}
\pndef{e14/finetune-cifar100-10t-cil/er/adamw0.05/shared/normsd}{0.002}
\pndef{e14/finetune-cifar100-10t-cil/er/adamw0.05/shared/probe}{97.5}
\pndef{e14/finetune-cifar100-10t-cil/er/adamw0.05/shared/probeend}{98.1}
\pndef{e14/finetune-cifar100-10t-cil/er/adamw0.05/shared/probeendsd}{0.1}
\pndef{e14/finetune-cifar100-10t-cil/er/adamw0.05/shared/probefinal}{97.3}
\pndef{e14/finetune-cifar100-10t-cil/er/adamw0.05/shared/probefinalsd}{0.1}
\pndef{e14/finetune-cifar100-10t-cil/er/adamw0.05/shared/probesd}{0.1}
\pndef{e14/finetune-cifar100-10t-cil/er/adamw0.05/shared/rec}{25.5}
\pndef{e14/finetune-cifar100-10t-cil/er/adamw0.05/shared/recsd}{0.8}
\pndef{e14/finetune-cifar100-10t-cil/er/adamw0.05/shared/restored}{95.9}
\pndef{e14/finetune-cifar100-10t-cil/er/adamw0.05/shared/restoredsd}{0.2}
\pndef{e14/finetune-cifar100-10t-cil/er/adamw0.05/shared/startnorm}{0.997}
\pndef{e14/finetune-cifar100-10t-cil/er/adamw0.05/shared/startnormsd}{0.000}
\pndef{e14/finetune-cifar100-10t-cil/er/adamw0.05/shared/til}{96.4}
\pndef{e14/finetune-cifar100-10t-cil/er/adamw0.05/shared/tilsd}{0.1}
\pndef{e14/finetune-cifar100-10t-cil/er/adamw0.05/shared/val}{76.6}
\pndef{e14/finetune-cifar100-10t-cil/er/adamw0.05/shared/valsd}{0.4}
\pndef{e14/finetune-cifar100-10t-cil/er/adamw0.05/shared_reinit/acc}{76.0}
\pndef{e14/finetune-cifar100-10t-cil/er/adamw0.05/shared_reinit/accsd}{0.7}
\pndef{e14/finetune-cifar100-10t-cil/er/adamw0.05/shared_reinit/cil}{76.0}
\pndef{e14/finetune-cifar100-10t-cil/er/adamw0.05/shared_reinit/cilsd}{0.7}
\pndef{e14/finetune-cifar100-10t-cil/er/adamw0.05/shared_reinit/end}{93.4}
\pndef{e14/finetune-cifar100-10t-cil/er/adamw0.05/shared_reinit/endsd}{0.3}
\pndef{e14/finetune-cifar100-10t-cil/er/adamw0.05/shared_reinit/erasure}{-14.5}
\pndef{e14/finetune-cifar100-10t-cil/er/adamw0.05/shared_reinit/erasurepair/ci}{[$-$16.6, $-$12.4]}
\pndef{e14/finetune-cifar100-10t-cil/er/adamw0.05/shared_reinit/erasurepair/diff}{$-$14.5}
\pndef{e14/finetune-cifar100-10t-cil/er/adamw0.05/shared_reinit/erasurepair/hw}{2.1}
\pndef{e14/finetune-cifar100-10t-cil/er/adamw0.05/shared_reinit/erasurepair/n}{3}
\pndef{e14/finetune-cifar100-10t-cil/er/adamw0.05/shared_reinit/erasurepair/p}{0.001}
\pndef{e14/finetune-cifar100-10t-cil/er/adamw0.05/shared_reinit/erasurepair/wins}{0/3}
\pndef{e14/finetune-cifar100-10t-cil/er/adamw0.05/shared_reinit/erasuresd}{0.8}
\pndef{e14/finetune-cifar100-10t-cil/er/adamw0.05/shared_reinit/floss}{0.8}
\pndef{e14/finetune-cifar100-10t-cil/er/adamw0.05/shared_reinit/flosssd}{0.2}
\pndef{e14/finetune-cifar100-10t-cil/er/adamw0.05/shared_reinit/misfit}{18.2}
\pndef{e14/finetune-cifar100-10t-cil/er/adamw0.05/shared_reinit/misfitsd}{0.9}
\pndef{e14/finetune-cifar100-10t-cil/er/adamw0.05/shared_reinit/n}{3}
\pndef{e14/finetune-cifar100-10t-cil/er/adamw0.05/shared_reinit/norm}{1.105}
\pndef{e14/finetune-cifar100-10t-cil/er/adamw0.05/shared_reinit/normsd}{0.007}
\pndef{e14/finetune-cifar100-10t-cil/er/adamw0.05/shared_reinit/probe}{97.3}
\pndef{e14/finetune-cifar100-10t-cil/er/adamw0.05/shared_reinit/probeend}{97.9}
\pndef{e14/finetune-cifar100-10t-cil/er/adamw0.05/shared_reinit/probeendsd}{0.1}
\pndef{e14/finetune-cifar100-10t-cil/er/adamw0.05/shared_reinit/probefinal}{97.0}
\pndef{e14/finetune-cifar100-10t-cil/er/adamw0.05/shared_reinit/probefinalsd}{0.1}
\pndef{e14/finetune-cifar100-10t-cil/er/adamw0.05/shared_reinit/probesd}{0.1}
\pndef{e14/finetune-cifar100-10t-cil/er/adamw0.05/shared_reinit/rec}{26.4}
\pndef{e14/finetune-cifar100-10t-cil/er/adamw0.05/shared_reinit/recsd}{0.7}
\pndef{e14/finetune-cifar100-10t-cil/er/adamw0.05/shared_reinit/restored}{78.9}
\pndef{e14/finetune-cifar100-10t-cil/er/adamw0.05/shared_reinit/restoredsd}{0.9}
\pndef{e14/finetune-cifar100-10t-cil/er/adamw0.05/shared_reinit/startnorm}{0.997}
\pndef{e14/finetune-cifar100-10t-cil/er/adamw0.05/shared_reinit/startnormsd}{0.000}
\pndef{e14/finetune-cifar100-10t-cil/er/adamw0.05/shared_reinit/til}{93.9}
\pndef{e14/finetune-cifar100-10t-cil/er/adamw0.05/shared_reinit/tilsd}{0.3}
\pndef{e14/finetune-cifar100-10t-cil/er/adamw0.05/shared_reinit/val}{76.0}
\pndef{e14/finetune-cifar100-10t-cil/er/adamw0.05/shared_reinit/valsd}{0.9}
\pndef{e14/finetune-cifar100-10t-keep/er/adam0/shared/acc}{96.9}
\pndef{e14/finetune-cifar100-10t-keep/er/adam0/shared/accsd}{0.1}
\pndef{e14/finetune-cifar100-10t-keep/er/adam0/shared/cil}{70.2}
\pndef{e14/finetune-cifar100-10t-keep/er/adam0/shared/cilsd}{1.2}
\pndef{e14/finetune-cifar100-10t-keep/er/adam0/shared/end}{96.7}
\pndef{e14/finetune-cifar100-10t-keep/er/adam0/shared/endsd}{0.1}
\pndef{e14/finetune-cifar100-10t-keep/er/adam0/shared/erasure}{0.0}
\pndef{e14/finetune-cifar100-10t-keep/er/adam0/shared/erasurepair/ci}{[$-$0.1, $+$0.1]}
\pndef{e14/finetune-cifar100-10t-keep/er/adam0/shared/erasurepair/diff}{0.0}
\pndef{e14/finetune-cifar100-10t-keep/er/adam0/shared/erasurepair/hw}{0.1}
\pndef{e14/finetune-cifar100-10t-keep/er/adam0/shared/erasurepair/n}{3}
\pndef{e14/finetune-cifar100-10t-keep/er/adam0/shared/erasurepair/p}{0.578}
\pndef{e14/finetune-cifar100-10t-keep/er/adam0/shared/erasurepair/wins}{2/3}
\pndef{e14/finetune-cifar100-10t-keep/er/adam0/shared/erasuresd}{0.0}
\pndef{e14/finetune-cifar100-10t-keep/er/adam0/shared/floss}{0.8}
\pndef{e14/finetune-cifar100-10t-keep/er/adam0/shared/flosssd}{0.1}
\pndef{e14/finetune-cifar100-10t-keep/er/adam0/shared/misfit}{0.5}
\pndef{e14/finetune-cifar100-10t-keep/er/adam0/shared/misfitsd}{0.1}
\pndef{e14/finetune-cifar100-10t-keep/er/adam0/shared/n}{3}
\pndef{e14/finetune-cifar100-10t-keep/er/adam0/shared/norm}{1.027}
\pndef{e14/finetune-cifar100-10t-keep/er/adam0/shared/normsd}{0.001}
\pndef{e14/finetune-cifar100-10t-keep/er/adam0/shared/probe}{97.4}
\pndef{e14/finetune-cifar100-10t-keep/er/adam0/shared/probeend}{98.0}
\pndef{e14/finetune-cifar100-10t-keep/er/adam0/shared/probeendsd}{0.1}
\pndef{e14/finetune-cifar100-10t-keep/er/adam0/shared/probefinal}{97.2}
\pndef{e14/finetune-cifar100-10t-keep/er/adam0/shared/probefinalsd}{0.2}
\pndef{e14/finetune-cifar100-10t-keep/er/adam0/shared/probesd}{0.2}
\pndef{e14/finetune-cifar100-10t-keep/er/adam0/shared/rec}{25.7}
\pndef{e14/finetune-cifar100-10t-keep/er/adam0/shared/recsd}{0.5}
\pndef{e14/finetune-cifar100-10t-keep/er/adam0/shared/restored}{96.7}
\pndef{e14/finetune-cifar100-10t-keep/er/adam0/shared/restoredsd}{0.2}
\pndef{e14/finetune-cifar100-10t-keep/er/adam0/shared/startnorm}{1.000}
\pndef{e14/finetune-cifar100-10t-keep/er/adam0/shared/startnormsd}{0.000}
\pndef{e14/finetune-cifar100-10t-keep/er/adam0/shared/til}{96.9}
\pndef{e14/finetune-cifar100-10t-keep/er/adam0/shared/tilsd}{0.1}
\pndef{e14/finetune-cifar100-10t-keep/er/adam0/shared/val}{96.9}
\pndef{e14/finetune-cifar100-10t-keep/er/adam0/shared/valsd}{0.2}
\pndef{e14/finetune-cifar100-10t-keep/er/adaml21e-4/shared/acc}{96.4}
\pndef{e14/finetune-cifar100-10t-keep/er/adaml21e-4/shared/accsd}{0.3}
\pndef{e14/finetune-cifar100-10t-keep/er/adaml21e-4/shared/cil}{70.8}
\pndef{e14/finetune-cifar100-10t-keep/er/adaml21e-4/shared/cilsd}{0.6}
\pndef{e14/finetune-cifar100-10t-keep/er/adaml21e-4/shared/end}{96.1}
\pndef{e14/finetune-cifar100-10t-keep/er/adaml21e-4/shared/endsd}{0.3}
\pndef{e14/finetune-cifar100-10t-keep/er/adaml21e-4/shared/erasure}{-0.1}
\pndef{e14/finetune-cifar100-10t-keep/er/adaml21e-4/shared/erasurepair/ci}{[$-$0.1, 0.0]}
\pndef{e14/finetune-cifar100-10t-keep/er/adaml21e-4/shared/erasurepair/diff}{$-$0.1}
\pndef{e14/finetune-cifar100-10t-keep/er/adaml21e-4/shared/erasurepair/hw}{0.1}
\pndef{e14/finetune-cifar100-10t-keep/er/adaml21e-4/shared/erasurepair/n}{3}
\pndef{e14/finetune-cifar100-10t-keep/er/adaml21e-4/shared/erasurepair/p}{0.102}
\pndef{e14/finetune-cifar100-10t-keep/er/adaml21e-4/shared/erasurepair/wins}{0/3}
\pndef{e14/finetune-cifar100-10t-keep/er/adaml21e-4/shared/erasuresd}{0.0}
\pndef{e14/finetune-cifar100-10t-keep/er/adaml21e-4/shared/floss}{1.1}
\pndef{e14/finetune-cifar100-10t-keep/er/adaml21e-4/shared/flosssd}{0.2}
\pndef{e14/finetune-cifar100-10t-keep/er/adaml21e-4/shared/misfit}{0.8}
\pndef{e14/finetune-cifar100-10t-keep/er/adaml21e-4/shared/misfitsd}{0.1}
\pndef{e14/finetune-cifar100-10t-keep/er/adaml21e-4/shared/n}{3}
\pndef{e14/finetune-cifar100-10t-keep/er/adaml21e-4/shared/norm}{1.088}
\pndef{e14/finetune-cifar100-10t-keep/er/adaml21e-4/shared/normsd}{0.001}
\pndef{e14/finetune-cifar100-10t-keep/er/adaml21e-4/shared/probe}{97.1}
\pndef{e14/finetune-cifar100-10t-keep/er/adaml21e-4/shared/probeend}{98.0}
\pndef{e14/finetune-cifar100-10t-keep/er/adaml21e-4/shared/probeendsd}{0.1}
\pndef{e14/finetune-cifar100-10t-keep/er/adaml21e-4/shared/probefinal}{96.9}
\pndef{e14/finetune-cifar100-10t-keep/er/adaml21e-4/shared/probefinalsd}{0.2}
\pndef{e14/finetune-cifar100-10t-keep/er/adaml21e-4/shared/probesd}{0.2}
\pndef{e14/finetune-cifar100-10t-keep/er/adaml21e-4/shared/rec}{17.1}
\pndef{e14/finetune-cifar100-10t-keep/er/adaml21e-4/shared/recsd}{2.8}
\pndef{e14/finetune-cifar100-10t-keep/er/adaml21e-4/shared/restored}{96.1}
\pndef{e14/finetune-cifar100-10t-keep/er/adaml21e-4/shared/restoredsd}{0.3}
\pndef{e14/finetune-cifar100-10t-keep/er/adaml21e-4/shared/startnorm}{0.149}
\pndef{e14/finetune-cifar100-10t-keep/er/adaml21e-4/shared/startnormsd}{0.001}
\pndef{e14/finetune-cifar100-10t-keep/er/adaml21e-4/shared/til}{96.4}
\pndef{e14/finetune-cifar100-10t-keep/er/adaml21e-4/shared/tilsd}{0.3}
\pndef{e14/finetune-cifar100-10t-keep/er/adaml21e-4/shared/val}{96.6}
\pndef{e14/finetune-cifar100-10t-keep/er/adaml21e-4/shared/valsd}{0.3}
\pndef{e14/finetune-cifar100-10t-keep/er/adamw0.05/shared/acc}{96.9}
\pndef{e14/finetune-cifar100-10t-keep/er/adamw0.05/shared/accsd}{0.1}
\pndef{e14/finetune-cifar100-10t-keep/er/adamw0.05/shared/cil}{70.5}
\pndef{e14/finetune-cifar100-10t-keep/er/adamw0.05/shared/cilsd}{1.4}
\pndef{e14/finetune-cifar100-10t-keep/er/adamw0.05/shared/end}{96.7}
\pndef{e14/finetune-cifar100-10t-keep/er/adamw0.05/shared/endsd}{0.1}
\pndef{e14/finetune-cifar100-10t-keep/er/adamw0.05/shared/erasure}{-0.0}
\pndef{e14/finetune-cifar100-10t-keep/er/adamw0.05/shared/erasurepair/ci}{[$-$0.2, $+$0.1]}
\pndef{e14/finetune-cifar100-10t-keep/er/adamw0.05/shared/erasurepair/diff}{0.0}
\pndef{e14/finetune-cifar100-10t-keep/er/adamw0.05/shared/erasurepair/hw}{0.1}
\pndef{e14/finetune-cifar100-10t-keep/er/adamw0.05/shared/erasurepair/n}{3}
\pndef{e14/finetune-cifar100-10t-keep/er/adamw0.05/shared/erasurepair/p}{0.329}
\pndef{e14/finetune-cifar100-10t-keep/er/adamw0.05/shared/erasurepair/wins}{1/3}
\pndef{e14/finetune-cifar100-10t-keep/er/adamw0.05/shared/erasuresd}{0.1}
\pndef{e14/finetune-cifar100-10t-keep/er/adamw0.05/shared/floss}{0.7}
\pndef{e14/finetune-cifar100-10t-keep/er/adamw0.05/shared/flosssd}{0.1}
\pndef{e14/finetune-cifar100-10t-keep/er/adamw0.05/shared/misfit}{0.6}
\pndef{e14/finetune-cifar100-10t-keep/er/adamw0.05/shared/misfitsd}{0.1}
\pndef{e14/finetune-cifar100-10t-keep/er/adamw0.05/shared/n}{3}
\pndef{e14/finetune-cifar100-10t-keep/er/adamw0.05/shared/norm}{1.023}
\pndef{e14/finetune-cifar100-10t-keep/er/adamw0.05/shared/normsd}{0.001}
\pndef{e14/finetune-cifar100-10t-keep/er/adamw0.05/shared/probe}{97.5}
\pndef{e14/finetune-cifar100-10t-keep/er/adamw0.05/shared/probeend}{98.1}
\pndef{e14/finetune-cifar100-10t-keep/er/adamw0.05/shared/probeendsd}{0.2}
\pndef{e14/finetune-cifar100-10t-keep/er/adamw0.05/shared/probefinal}{97.3}
\pndef{e14/finetune-cifar100-10t-keep/er/adamw0.05/shared/probefinalsd}{0.0}
\pndef{e14/finetune-cifar100-10t-keep/er/adamw0.05/shared/probesd}{0.0}
\pndef{e14/finetune-cifar100-10t-keep/er/adamw0.05/shared/rec}{24.3}
\pndef{e14/finetune-cifar100-10t-keep/er/adamw0.05/shared/recsd}{0.6}
\pndef{e14/finetune-cifar100-10t-keep/er/adamw0.05/shared/restored}{96.7}
\pndef{e14/finetune-cifar100-10t-keep/er/adamw0.05/shared/restoredsd}{0.1}
\pndef{e14/finetune-cifar100-10t-keep/er/adamw0.05/shared/startnorm}{0.997}
\pndef{e14/finetune-cifar100-10t-keep/er/adamw0.05/shared/startnormsd}{0.000}
\pndef{e14/finetune-cifar100-10t-keep/er/adamw0.05/shared/til}{96.9}
\pndef{e14/finetune-cifar100-10t-keep/er/adamw0.05/shared/tilsd}{0.1}
\pndef{e14/finetune-cifar100-10t-keep/er/adamw0.05/shared/val}{97.1}
\pndef{e14/finetune-cifar100-10t-keep/er/adamw0.05/shared/valsd}{0.3}
\pndef{e14/finetune-cifar100-10t-keep/uniform/adam0/shared/acc}{93.4}
\pndef{e14/finetune-cifar100-10t-keep/uniform/adam0/shared/accsd}{0.6}
\pndef{e14/finetune-cifar100-10t-keep/uniform/adam0/shared/cil}{49.5}
\pndef{e14/finetune-cifar100-10t-keep/uniform/adam0/shared/cilsd}{1.8}
\pndef{e14/finetune-cifar100-10t-keep/uniform/adam0/shared/end}{92.8}
\pndef{e14/finetune-cifar100-10t-keep/uniform/adam0/shared/endsd}{0.7}
\pndef{e14/finetune-cifar100-10t-keep/uniform/adam0/shared/erasure}{0.1}
\pndef{e14/finetune-cifar100-10t-keep/uniform/adam0/shared/erasurepair/ci}{[$-$0.2, $+$0.4]}
\pndef{e14/finetune-cifar100-10t-keep/uniform/adam0/shared/erasurepair/diff}{$+$0.1}
\pndef{e14/finetune-cifar100-10t-keep/uniform/adam0/shared/erasurepair/hw}{0.3}
\pndef{e14/finetune-cifar100-10t-keep/uniform/adam0/shared/erasurepair/n}{3}
\pndef{e14/finetune-cifar100-10t-keep/uniform/adam0/shared/erasurepair/p}{0.208}
\pndef{e14/finetune-cifar100-10t-keep/uniform/adam0/shared/erasurepair/wins}{2/3}
\pndef{e14/finetune-cifar100-10t-keep/uniform/adam0/shared/erasuresd}{0.1}
\pndef{e14/finetune-cifar100-10t-keep/uniform/adam0/shared/floss}{1.3}
\pndef{e14/finetune-cifar100-10t-keep/uniform/adam0/shared/flosssd}{0.2}
\pndef{e14/finetune-cifar100-10t-keep/uniform/adam0/shared/misfit}{3.7}
\pndef{e14/finetune-cifar100-10t-keep/uniform/adam0/shared/misfitsd}{0.5}
\pndef{e14/finetune-cifar100-10t-keep/uniform/adam0/shared/n}{3}
\pndef{e14/finetune-cifar100-10t-keep/uniform/adam0/shared/norm}{1.001}
\pndef{e14/finetune-cifar100-10t-keep/uniform/adam0/shared/normsd}{0.000}
\pndef{e14/finetune-cifar100-10t-keep/uniform/adam0/shared/probe}{96.9}
\pndef{e14/finetune-cifar100-10t-keep/uniform/adam0/shared/probeend}{97.9}
\pndef{e14/finetune-cifar100-10t-keep/uniform/adam0/shared/probeendsd}{0.1}
\pndef{e14/finetune-cifar100-10t-keep/uniform/adam0/shared/probefinal}{96.7}
\pndef{e14/finetune-cifar100-10t-keep/uniform/adam0/shared/probefinalsd}{0.1}
\pndef{e14/finetune-cifar100-10t-keep/uniform/adam0/shared/probesd}{0.1}
\pndef{e14/finetune-cifar100-10t-keep/uniform/adam0/shared/rec}{39.0}
\pndef{e14/finetune-cifar100-10t-keep/uniform/adam0/shared/recsd}{3.4}
\pndef{e14/finetune-cifar100-10t-keep/uniform/adam0/shared/restored}{93.0}
\pndef{e14/finetune-cifar100-10t-keep/uniform/adam0/shared/restoredsd}{0.6}
\pndef{e14/finetune-cifar100-10t-keep/uniform/adam0/shared/startnorm}{1.000}
\pndef{e14/finetune-cifar100-10t-keep/uniform/adam0/shared/startnormsd}{0.000}
\pndef{e14/finetune-cifar100-10t-keep/uniform/adam0/shared/til}{93.4}
\pndef{e14/finetune-cifar100-10t-keep/uniform/adam0/shared/tilsd}{0.6}
\pndef{e14/finetune-cifar100-10t-keep/uniform/adam0/shared/val}{93.6}
\pndef{e14/finetune-cifar100-10t-keep/uniform/adam0/shared/valsd}{0.5}
\pndef{e14/finetune-cifar100-10t-keep/uniform/adaml21e-4/shared/acc}{91.6}
\pndef{e14/finetune-cifar100-10t-keep/uniform/adaml21e-4/shared/accsd}{0.8}
\pndef{e14/finetune-cifar100-10t-keep/uniform/adaml21e-4/shared/cil}{45.3}
\pndef{e14/finetune-cifar100-10t-keep/uniform/adaml21e-4/shared/cilsd}{2.4}
\pndef{e14/finetune-cifar100-10t-keep/uniform/adaml21e-4/shared/end}{90.8}
\pndef{e14/finetune-cifar100-10t-keep/uniform/adaml21e-4/shared/endsd}{0.9}
\pndef{e14/finetune-cifar100-10t-keep/uniform/adaml21e-4/shared/erasure}{0.2}
\pndef{e14/finetune-cifar100-10t-keep/uniform/adaml21e-4/shared/erasurepair/ci}{[0.0, $+$0.3]}
\pndef{e14/finetune-cifar100-10t-keep/uniform/adaml21e-4/shared/erasurepair/diff}{$+$0.2}
\pndef{e14/finetune-cifar100-10t-keep/uniform/adaml21e-4/shared/erasurepair/hw}{0.1}
\pndef{e14/finetune-cifar100-10t-keep/uniform/adaml21e-4/shared/erasurepair/n}{3}
\pndef{e14/finetune-cifar100-10t-keep/uniform/adaml21e-4/shared/erasurepair/p}{0.033}
\pndef{e14/finetune-cifar100-10t-keep/uniform/adaml21e-4/shared/erasurepair/wins}{3/3}
\pndef{e14/finetune-cifar100-10t-keep/uniform/adaml21e-4/shared/erasuresd}{0.1}
\pndef{e14/finetune-cifar100-10t-keep/uniform/adaml21e-4/shared/floss}{1.7}
\pndef{e14/finetune-cifar100-10t-keep/uniform/adaml21e-4/shared/flosssd}{0.2}
\pndef{e14/finetune-cifar100-10t-keep/uniform/adaml21e-4/shared/misfit}{5.2}
\pndef{e14/finetune-cifar100-10t-keep/uniform/adaml21e-4/shared/misfitsd}{0.6}
\pndef{e14/finetune-cifar100-10t-keep/uniform/adaml21e-4/shared/n}{3}
\pndef{e14/finetune-cifar100-10t-keep/uniform/adaml21e-4/shared/norm}{1.004}
\pndef{e14/finetune-cifar100-10t-keep/uniform/adaml21e-4/shared/normsd}{0.001}
\pndef{e14/finetune-cifar100-10t-keep/uniform/adaml21e-4/shared/probe}{96.4}
\pndef{e14/finetune-cifar100-10t-keep/uniform/adaml21e-4/shared/probeend}{97.9}
\pndef{e14/finetune-cifar100-10t-keep/uniform/adaml21e-4/shared/probeendsd}{0.0}
\pndef{e14/finetune-cifar100-10t-keep/uniform/adaml21e-4/shared/probefinal}{96.2}
\pndef{e14/finetune-cifar100-10t-keep/uniform/adaml21e-4/shared/probefinalsd}{0.3}
\pndef{e14/finetune-cifar100-10t-keep/uniform/adaml21e-4/shared/probesd}{0.3}
\pndef{e14/finetune-cifar100-10t-keep/uniform/adaml21e-4/shared/rec}{41.5}
\pndef{e14/finetune-cifar100-10t-keep/uniform/adaml21e-4/shared/recsd}{1.3}
\pndef{e14/finetune-cifar100-10t-keep/uniform/adaml21e-4/shared/restored}{91.0}
\pndef{e14/finetune-cifar100-10t-keep/uniform/adaml21e-4/shared/restoredsd}{0.9}
\pndef{e14/finetune-cifar100-10t-keep/uniform/adaml21e-4/shared/startnorm}{0.149}
\pndef{e14/finetune-cifar100-10t-keep/uniform/adaml21e-4/shared/startnormsd}{0.001}
\pndef{e14/finetune-cifar100-10t-keep/uniform/adaml21e-4/shared/til}{91.6}
\pndef{e14/finetune-cifar100-10t-keep/uniform/adaml21e-4/shared/tilsd}{0.8}
\pndef{e14/finetune-cifar100-10t-keep/uniform/adaml21e-4/shared/val}{91.6}
\pndef{e14/finetune-cifar100-10t-keep/uniform/adaml21e-4/shared/valsd}{1.1}
\pndef{e14/finetune-cifar100-10t-keep/uniform/adamw0.05/shared/acc}{93.3}
\pndef{e14/finetune-cifar100-10t-keep/uniform/adamw0.05/shared/accsd}{0.4}
\pndef{e14/finetune-cifar100-10t-keep/uniform/adamw0.05/shared/cil}{49.3}
\pndef{e14/finetune-cifar100-10t-keep/uniform/adamw0.05/shared/cilsd}{1.4}
\pndef{e14/finetune-cifar100-10t-keep/uniform/adamw0.05/shared/end}{92.7}
\pndef{e14/finetune-cifar100-10t-keep/uniform/adamw0.05/shared/endsd}{0.4}
\pndef{e14/finetune-cifar100-10t-keep/uniform/adamw0.05/shared/erasure}{0.1}
\pndef{e14/finetune-cifar100-10t-keep/uniform/adamw0.05/shared/erasurepair/ci}{[0.0, $+$0.2]}
\pndef{e14/finetune-cifar100-10t-keep/uniform/adamw0.05/shared/erasurepair/diff}{$+$0.1}
\pndef{e14/finetune-cifar100-10t-keep/uniform/adamw0.05/shared/erasurepair/hw}{0.1}
\pndef{e14/finetune-cifar100-10t-keep/uniform/adamw0.05/shared/erasurepair/n}{3}
\pndef{e14/finetune-cifar100-10t-keep/uniform/adamw0.05/shared/erasurepair/p}{0.109}
\pndef{e14/finetune-cifar100-10t-keep/uniform/adamw0.05/shared/erasurepair/wins}{3/3}
\pndef{e14/finetune-cifar100-10t-keep/uniform/adamw0.05/shared/erasuresd}{0.0}
\pndef{e14/finetune-cifar100-10t-keep/uniform/adamw0.05/shared/floss}{1.4}
\pndef{e14/finetune-cifar100-10t-keep/uniform/adamw0.05/shared/flosssd}{0.1}
\pndef{e14/finetune-cifar100-10t-keep/uniform/adamw0.05/shared/misfit}{3.8}
\pndef{e14/finetune-cifar100-10t-keep/uniform/adamw0.05/shared/misfitsd}{0.5}
\pndef{e14/finetune-cifar100-10t-keep/uniform/adamw0.05/shared/n}{3}
\pndef{e14/finetune-cifar100-10t-keep/uniform/adamw0.05/shared/norm}{0.998}
\pndef{e14/finetune-cifar100-10t-keep/uniform/adamw0.05/shared/normsd}{0.000}
\pndef{e14/finetune-cifar100-10t-keep/uniform/adamw0.05/shared/probe}{96.8}
\pndef{e14/finetune-cifar100-10t-keep/uniform/adamw0.05/shared/probeend}{98.0}
\pndef{e14/finetune-cifar100-10t-keep/uniform/adamw0.05/shared/probeendsd}{0.1}
\pndef{e14/finetune-cifar100-10t-keep/uniform/adamw0.05/shared/probefinal}{96.5}
\pndef{e14/finetune-cifar100-10t-keep/uniform/adamw0.05/shared/probefinalsd}{0.1}
\pndef{e14/finetune-cifar100-10t-keep/uniform/adamw0.05/shared/probesd}{0.1}
\pndef{e14/finetune-cifar100-10t-keep/uniform/adamw0.05/shared/rec}{41.2}
\pndef{e14/finetune-cifar100-10t-keep/uniform/adamw0.05/shared/recsd}{3.5}
\pndef{e14/finetune-cifar100-10t-keep/uniform/adamw0.05/shared/restored}{92.8}
\pndef{e14/finetune-cifar100-10t-keep/uniform/adamw0.05/shared/restoredsd}{0.4}
\pndef{e14/finetune-cifar100-10t-keep/uniform/adamw0.05/shared/startnorm}{0.997}
\pndef{e14/finetune-cifar100-10t-keep/uniform/adamw0.05/shared/startnormsd}{0.000}
\pndef{e14/finetune-cifar100-10t-keep/uniform/adamw0.05/shared/til}{93.3}
\pndef{e14/finetune-cifar100-10t-keep/uniform/adamw0.05/shared/tilsd}{0.4}
\pndef{e14/finetune-cifar100-10t-keep/uniform/adamw0.05/shared/val}{93.8}
\pndef{e14/finetune-cifar100-10t-keep/uniform/adamw0.05/shared/valsd}{0.3}
\pndef{e14/finetune-cifar100-10t/er/adam0/shared/acc}{96.4}
\pndef{e14/finetune-cifar100-10t/er/adam0/shared/accsd}{0.1}
\pndef{e14/finetune-cifar100-10t/er/adam0/shared/cil}{71.9}
\pndef{e14/finetune-cifar100-10t/er/adam0/shared/cilsd}{0.7}
\pndef{e14/finetune-cifar100-10t/er/adam0/shared/end}{96.1}
\pndef{e14/finetune-cifar100-10t/er/adam0/shared/endsd}{0.2}
\pndef{e14/finetune-cifar100-10t/er/adam0/shared/erasure}{-0.2}
\pndef{e14/finetune-cifar100-10t/er/adam0/shared/erasurepair/ci}{[$-$0.4, $-$0.1]}
\pndef{e14/finetune-cifar100-10t/er/adam0/shared/erasurepair/diff}{$-$0.2}
\pndef{e14/finetune-cifar100-10t/er/adam0/shared/erasurepair/hw}{0.1}
\pndef{e14/finetune-cifar100-10t/er/adam0/shared/erasurepair/n}{5}
\pndef{e14/finetune-cifar100-10t/er/adam0/shared/erasurepair/p}{0.005}
\pndef{e14/finetune-cifar100-10t/er/adam0/shared/erasurepair/wins}{0/5}
\pndef{e14/finetune-cifar100-10t/er/adam0/shared/erasuresd}{0.1}
\pndef{e14/finetune-cifar100-10t/er/adam0/shared/floss}{1.1}
\pndef{e14/finetune-cifar100-10t/er/adam0/shared/flosssd}{0.1}
\pndef{e14/finetune-cifar100-10t/er/adam0/shared/misfit}{0.9}
\pndef{e14/finetune-cifar100-10t/er/adam0/shared/misfitsd}{0.1}
\pndef{e14/finetune-cifar100-10t/er/adam0/shared/n}{5}
\pndef{e14/finetune-cifar100-10t/er/adam0/shared/norm}{1.147}
\pndef{e14/finetune-cifar100-10t/er/adam0/shared/normsd}{0.003}
\pndef{e14/finetune-cifar100-10t/er/adam0/shared/probe}{97.0}
\pndef{e14/finetune-cifar100-10t/er/adam0/shared/probeend}{97.9}
\pndef{e14/finetune-cifar100-10t/er/adam0/shared/probeendsd}{0.1}
\pndef{e14/finetune-cifar100-10t/er/adam0/shared/probefinal}{96.8}
\pndef{e14/finetune-cifar100-10t/er/adam0/shared/probefinalsd}{0.1}
\pndef{e14/finetune-cifar100-10t/er/adam0/shared/probesd}{0.1}
\pndef{e14/finetune-cifar100-10t/er/adam0/shared/rec}{18.8}
\pndef{e14/finetune-cifar100-10t/er/adam0/shared/recsd}{1.6}
\pndef{e14/finetune-cifar100-10t/er/adam0/shared/restored}{95.9}
\pndef{e14/finetune-cifar100-10t/er/adam0/shared/restoredsd}{0.1}
\pndef{e14/finetune-cifar100-10t/er/adam0/shared/startnorm}{1.000}
\pndef{e14/finetune-cifar100-10t/er/adam0/shared/startnormsd}{0.000}
\pndef{e14/finetune-cifar100-10t/er/adam0/shared/til}{96.4}
\pndef{e14/finetune-cifar100-10t/er/adam0/shared/tilsd}{0.1}
\pndef{e14/finetune-cifar100-10t/er/adam0/shared/val}{96.5}
\pndef{e14/finetune-cifar100-10t/er/adam0/shared/valsd}{0.2}
\pndef{e14/finetune-cifar100-10t/er/adaml21e-4/shared/acc}{93.1}
\pndef{e14/finetune-cifar100-10t/er/adaml21e-4/shared/accsd}{0.4}
\pndef{e14/finetune-cifar100-10t/er/adaml21e-4/shared/cil}{49.5}
\pndef{e14/finetune-cifar100-10t/er/adaml21e-4/shared/cilsd}{1.5}
\pndef{e14/finetune-cifar100-10t/er/adaml21e-4/shared/end}{92.5}
\pndef{e14/finetune-cifar100-10t/er/adaml21e-4/shared/endsd}{0.4}
\pndef{e14/finetune-cifar100-10t/er/adaml21e-4/shared/erasure}{-0.3}
\pndef{e14/finetune-cifar100-10t/er/adaml21e-4/shared/erasurepair/ci}{[$-$0.5, $-$0.1]}
\pndef{e14/finetune-cifar100-10t/er/adaml21e-4/shared/erasurepair/diff}{$-$0.3}
\pndef{e14/finetune-cifar100-10t/er/adaml21e-4/shared/erasurepair/hw}{0.2}
\pndef{e14/finetune-cifar100-10t/er/adaml21e-4/shared/erasurepair/n}{5}
\pndef{e14/finetune-cifar100-10t/er/adaml21e-4/shared/erasurepair/p}{0.009}
\pndef{e14/finetune-cifar100-10t/er/adaml21e-4/shared/erasurepair/wins}{0/5}
\pndef{e14/finetune-cifar100-10t/er/adaml21e-4/shared/erasuresd}{0.2}
\pndef{e14/finetune-cifar100-10t/er/adaml21e-4/shared/floss}{2.5}
\pndef{e14/finetune-cifar100-10t/er/adaml21e-4/shared/flosssd}{0.3}
\pndef{e14/finetune-cifar100-10t/er/adaml21e-4/shared/misfit}{2.9}
\pndef{e14/finetune-cifar100-10t/er/adaml21e-4/shared/misfitsd}{0.2}
\pndef{e14/finetune-cifar100-10t/er/adaml21e-4/shared/n}{5}
\pndef{e14/finetune-cifar100-10t/er/adaml21e-4/shared/norm}{1.601}
\pndef{e14/finetune-cifar100-10t/er/adaml21e-4/shared/normsd}{0.006}
\pndef{e14/finetune-cifar100-10t/er/adaml21e-4/shared/probe}{95.4}
\pndef{e14/finetune-cifar100-10t/er/adaml21e-4/shared/probeend}{97.5}
\pndef{e14/finetune-cifar100-10t/er/adaml21e-4/shared/probeendsd}{0.1}
\pndef{e14/finetune-cifar100-10t/er/adaml21e-4/shared/probefinal}{95.0}
\pndef{e14/finetune-cifar100-10t/er/adaml21e-4/shared/probefinalsd}{0.3}
\pndef{e14/finetune-cifar100-10t/er/adaml21e-4/shared/probesd}{0.3}
\pndef{e14/finetune-cifar100-10t/er/adaml21e-4/shared/rec}{2.3}
\pndef{e14/finetune-cifar100-10t/er/adaml21e-4/shared/recsd}{0.5}
\pndef{e14/finetune-cifar100-10t/er/adaml21e-4/shared/restored}{92.2}
\pndef{e14/finetune-cifar100-10t/er/adaml21e-4/shared/restoredsd}{0.3}
\pndef{e14/finetune-cifar100-10t/er/adaml21e-4/shared/startnorm}{0.116}
\pndef{e14/finetune-cifar100-10t/er/adaml21e-4/shared/startnormsd}{0.001}
\pndef{e14/finetune-cifar100-10t/er/adaml21e-4/shared/til}{93.1}
\pndef{e14/finetune-cifar100-10t/er/adaml21e-4/shared/tilsd}{0.4}
\pndef{e14/finetune-cifar100-10t/er/adaml21e-4/shared/val}{93.3}
\pndef{e14/finetune-cifar100-10t/er/adaml21e-4/shared/valsd}{0.2}
\pndef{e14/finetune-cifar100-10t/er/adamw0.05/shared/acc}{96.2}
\pndef{e14/finetune-cifar100-10t/er/adamw0.05/shared/accsd}{0.4}
\pndef{e14/finetune-cifar100-10t/er/adamw0.05/shared/cil}{71.6}
\pndef{e14/finetune-cifar100-10t/er/adamw0.05/shared/cilsd}{1.6}
\pndef{e14/finetune-cifar100-10t/er/adamw0.05/shared/end}{95.9}
\pndef{e14/finetune-cifar100-10t/er/adamw0.05/shared/endsd}{0.4}
\pndef{e14/finetune-cifar100-10t/er/adamw0.05/shared/erasure}{-0.1}
\pndef{e14/finetune-cifar100-10t/er/adamw0.05/shared/erasurepair/ci}{[$-$0.3, $+$0.1]}
\pndef{e14/finetune-cifar100-10t/er/adamw0.05/shared/erasurepair/diff}{$-$0.1}
\pndef{e14/finetune-cifar100-10t/er/adamw0.05/shared/erasurepair/hw}{0.2}
\pndef{e14/finetune-cifar100-10t/er/adamw0.05/shared/erasurepair/n}{5}
\pndef{e14/finetune-cifar100-10t/er/adamw0.05/shared/erasurepair/p}{0.207}
\pndef{e14/finetune-cifar100-10t/er/adamw0.05/shared/erasurepair/wins}{2/5}
\pndef{e14/finetune-cifar100-10t/er/adamw0.05/shared/erasuresd}{0.2}
\pndef{e14/finetune-cifar100-10t/er/adamw0.05/shared/floss}{1.1}
\pndef{e14/finetune-cifar100-10t/er/adamw0.05/shared/flosssd}{0.1}
\pndef{e14/finetune-cifar100-10t/er/adamw0.05/shared/misfit}{1.0}
\pndef{e14/finetune-cifar100-10t/er/adamw0.05/shared/misfitsd}{0.3}
\pndef{e14/finetune-cifar100-10t/er/adamw0.05/shared/n}{5}
\pndef{e14/finetune-cifar100-10t/er/adamw0.05/shared/norm}{1.143}
\pndef{e14/finetune-cifar100-10t/er/adamw0.05/shared/normsd}{0.005}
\pndef{e14/finetune-cifar100-10t/er/adamw0.05/shared/probe}{97.0}
\pndef{e14/finetune-cifar100-10t/er/adamw0.05/shared/probeend}{98.0}
\pndef{e14/finetune-cifar100-10t/er/adamw0.05/shared/probeendsd}{0.1}
\pndef{e14/finetune-cifar100-10t/er/adamw0.05/shared/probefinal}{96.8}
\pndef{e14/finetune-cifar100-10t/er/adamw0.05/shared/probefinalsd}{0.2}
\pndef{e14/finetune-cifar100-10t/er/adamw0.05/shared/probesd}{0.1}
\pndef{e14/finetune-cifar100-10t/er/adamw0.05/shared/rec}{18.0}
\pndef{e14/finetune-cifar100-10t/er/adamw0.05/shared/recsd}{1.7}
\pndef{e14/finetune-cifar100-10t/er/adamw0.05/shared/restored}{95.8}
\pndef{e14/finetune-cifar100-10t/er/adamw0.05/shared/restoredsd}{0.3}
\pndef{e14/finetune-cifar100-10t/er/adamw0.05/shared/startnorm}{0.997}
\pndef{e14/finetune-cifar100-10t/er/adamw0.05/shared/startnormsd}{0.000}
\pndef{e14/finetune-cifar100-10t/er/adamw0.05/shared/til}{96.2}
\pndef{e14/finetune-cifar100-10t/er/adamw0.05/shared/tilsd}{0.4}
\pndef{e14/finetune-cifar100-10t/er/adamw0.05/shared/val}{96.4}
\pndef{e14/finetune-cifar100-10t/er/adamw0.05/shared/valsd}{0.1}
\pndef{e14/finetune-cifar100-10t/uniform/adam0/shared/acc}{89.2}
\pndef{e14/finetune-cifar100-10t/uniform/adam0/shared/accsd}{0.8}
\pndef{e14/finetune-cifar100-10t/uniform/adam0/shared/cil}{38.0}
\pndef{e14/finetune-cifar100-10t/uniform/adam0/shared/cilsd}{2.7}
\pndef{e14/finetune-cifar100-10t/uniform/adam0/shared/end}{88.1}
\pndef{e14/finetune-cifar100-10t/uniform/adam0/shared/endsd}{0.9}
\pndef{e14/finetune-cifar100-10t/uniform/adam0/shared/erasure}{0.0}
\pndef{e14/finetune-cifar100-10t/uniform/adam0/shared/erasurepair/ci}{[0.0, 0.0]}
\pndef{e14/finetune-cifar100-10t/uniform/adam0/shared/erasurepair/diff}{0.0}
\pndef{e14/finetune-cifar100-10t/uniform/adam0/shared/erasurepair/hw}{0.0}
\pndef{e14/finetune-cifar100-10t/uniform/adam0/shared/erasurepair/n}{5}
\pndef{e14/finetune-cifar100-10t/uniform/adam0/shared/erasurepair/p}{--}
\pndef{e14/finetune-cifar100-10t/uniform/adam0/shared/erasurepair/wins}{0/5}
\pndef{e14/finetune-cifar100-10t/uniform/adam0/shared/erasuresd}{0.0}
\pndef{e14/finetune-cifar100-10t/uniform/adam0/shared/floss}{2.0}
\pndef{e14/finetune-cifar100-10t/uniform/adam0/shared/flosssd}{0.3}
\pndef{e14/finetune-cifar100-10t/uniform/adam0/shared/misfit}{7.8}
\pndef{e14/finetune-cifar100-10t/uniform/adam0/shared/misfitsd}{1.1}
\pndef{e14/finetune-cifar100-10t/uniform/adam0/shared/n}{5}
\pndef{e14/finetune-cifar100-10t/uniform/adam0/shared/norm}{1.000}
\pndef{e14/finetune-cifar100-10t/uniform/adam0/shared/normsd}{0.000}
\pndef{e14/finetune-cifar100-10t/uniform/adam0/shared/probe}{96.2}
\pndef{e14/finetune-cifar100-10t/uniform/adam0/shared/probeend}{97.9}
\pndef{e14/finetune-cifar100-10t/uniform/adam0/shared/probeendsd}{0.1}
\pndef{e14/finetune-cifar100-10t/uniform/adam0/shared/probefinal}{95.9}
\pndef{e14/finetune-cifar100-10t/uniform/adam0/shared/probefinalsd}{0.3}
\pndef{e14/finetune-cifar100-10t/uniform/adam0/shared/probesd}{0.3}
\pndef{e14/finetune-cifar100-10t/uniform/adam0/shared/rec}{55.3}
\pndef{e14/finetune-cifar100-10t/uniform/adam0/shared/recsd}{3.5}
\pndef{e14/finetune-cifar100-10t/uniform/adam0/shared/restored}{88.1}
\pndef{e14/finetune-cifar100-10t/uniform/adam0/shared/restoredsd}{0.9}
\pndef{e14/finetune-cifar100-10t/uniform/adam0/shared/startnorm}{1.000}
\pndef{e14/finetune-cifar100-10t/uniform/adam0/shared/startnormsd}{0.000}
\pndef{e14/finetune-cifar100-10t/uniform/adam0/shared/til}{89.2}
\pndef{e14/finetune-cifar100-10t/uniform/adam0/shared/tilsd}{0.8}
\pndef{e14/finetune-cifar100-10t/uniform/adam0/shared/val}{89.5}
\pndef{e14/finetune-cifar100-10t/uniform/adam0/shared/valsd}{1.0}
\pndef{e14/finetune-cifar100-10t/uniform/adaml21e-4/shared/acc}{25.2}
\pndef{e14/finetune-cifar100-10t/uniform/adaml21e-4/shared/accsd}{1.5}
\pndef{e14/finetune-cifar100-10t/uniform/adaml21e-4/shared/cil}{9.6}
\pndef{e14/finetune-cifar100-10t/uniform/adaml21e-4/shared/cilsd}{0.1}
\pndef{e14/finetune-cifar100-10t/uniform/adaml21e-4/shared/end}{17.2}
\pndef{e14/finetune-cifar100-10t/uniform/adaml21e-4/shared/endsd}{1.6}
\pndef{e14/finetune-cifar100-10t/uniform/adaml21e-4/shared/erasure}{35.2}
\pndef{e14/finetune-cifar100-10t/uniform/adaml21e-4/shared/erasurepair/ci}{[$+$32.4, $+$38.1]}
\pndef{e14/finetune-cifar100-10t/uniform/adaml21e-4/shared/erasurepair/diff}{$+$35.2}
\pndef{e14/finetune-cifar100-10t/uniform/adaml21e-4/shared/erasurepair/hw}{2.9}
\pndef{e14/finetune-cifar100-10t/uniform/adaml21e-4/shared/erasurepair/n}{5}
\pndef{e14/finetune-cifar100-10t/uniform/adaml21e-4/shared/erasurepair/p}{$<$0.001}
\pndef{e14/finetune-cifar100-10t/uniform/adaml21e-4/shared/erasurepair/wins}{5/5}
\pndef{e14/finetune-cifar100-10t/uniform/adaml21e-4/shared/erasuresd}{2.3}
\pndef{e14/finetune-cifar100-10t/uniform/adaml21e-4/shared/floss}{5.4}
\pndef{e14/finetune-cifar100-10t/uniform/adaml21e-4/shared/flosssd}{0.3}
\pndef{e14/finetune-cifar100-10t/uniform/adaml21e-4/shared/misfit}{39.3}
\pndef{e14/finetune-cifar100-10t/uniform/adaml21e-4/shared/misfitsd}{2.2}
\pndef{e14/finetune-cifar100-10t/uniform/adaml21e-4/shared/n}{5}
\pndef{e14/finetune-cifar100-10t/uniform/adaml21e-4/shared/norm}{0.007}
\pndef{e14/finetune-cifar100-10t/uniform/adaml21e-4/shared/normsd}{0.000}
\pndef{e14/finetune-cifar100-10t/uniform/adaml21e-4/shared/probe}{92.2}
\pndef{e14/finetune-cifar100-10t/uniform/adaml21e-4/shared/probeend}{97.1}
\pndef{e14/finetune-cifar100-10t/uniform/adaml21e-4/shared/probeendsd}{0.1}
\pndef{e14/finetune-cifar100-10t/uniform/adaml21e-4/shared/probefinal}{91.7}
\pndef{e14/finetune-cifar100-10t/uniform/adaml21e-4/shared/probefinalsd}{0.3}
\pndef{e14/finetune-cifar100-10t/uniform/adaml21e-4/shared/probesd}{0.3}
\pndef{e14/finetune-cifar100-10t/uniform/adaml21e-4/shared/rec}{100.0}
\pndef{e14/finetune-cifar100-10t/uniform/adaml21e-4/shared/recsd}{0.0}
\pndef{e14/finetune-cifar100-10t/uniform/adaml21e-4/shared/restored}{52.5}
\pndef{e14/finetune-cifar100-10t/uniform/adaml21e-4/shared/restoredsd}{2.5}
\pndef{e14/finetune-cifar100-10t/uniform/adaml21e-4/shared/startnorm}{0.116}
\pndef{e14/finetune-cifar100-10t/uniform/adaml21e-4/shared/startnormsd}{0.001}
\pndef{e14/finetune-cifar100-10t/uniform/adaml21e-4/shared/til}{25.2}
\pndef{e14/finetune-cifar100-10t/uniform/adaml21e-4/shared/tilsd}{1.5}
\pndef{e14/finetune-cifar100-10t/uniform/adaml21e-4/shared/val}{25.4}
\pndef{e14/finetune-cifar100-10t/uniform/adaml21e-4/shared/valsd}{1.6}
\pndef{e14/finetune-cifar100-10t/uniform/adamw0.05/shared/acc}{88.7}
\pndef{e14/finetune-cifar100-10t/uniform/adamw0.05/shared/accsd}{0.8}
\pndef{e14/finetune-cifar100-10t/uniform/adamw0.05/shared/cil}{36.9}
\pndef{e14/finetune-cifar100-10t/uniform/adamw0.05/shared/cilsd}{0.5}
\pndef{e14/finetune-cifar100-10t/uniform/adamw0.05/shared/end}{87.5}
\pndef{e14/finetune-cifar100-10t/uniform/adamw0.05/shared/endsd}{0.9}
\pndef{e14/finetune-cifar100-10t/uniform/adamw0.05/shared/erasure}{0.0}
\pndef{e14/finetune-cifar100-10t/uniform/adamw0.05/shared/erasurepair/ci}{[0.0, 0.0]}
\pndef{e14/finetune-cifar100-10t/uniform/adamw0.05/shared/erasurepair/diff}{0.0}
\pndef{e14/finetune-cifar100-10t/uniform/adamw0.05/shared/erasurepair/hw}{0.0}
\pndef{e14/finetune-cifar100-10t/uniform/adamw0.05/shared/erasurepair/n}{5}
\pndef{e14/finetune-cifar100-10t/uniform/adamw0.05/shared/erasurepair/p}{--}
\pndef{e14/finetune-cifar100-10t/uniform/adamw0.05/shared/erasurepair/wins}{0/5}
\pndef{e14/finetune-cifar100-10t/uniform/adamw0.05/shared/erasuresd}{0.0}
\pndef{e14/finetune-cifar100-10t/uniform/adamw0.05/shared/floss}{2.0}
\pndef{e14/finetune-cifar100-10t/uniform/adamw0.05/shared/flosssd}{0.2}
\pndef{e14/finetune-cifar100-10t/uniform/adamw0.05/shared/misfit}{8.3}
\pndef{e14/finetune-cifar100-10t/uniform/adamw0.05/shared/misfitsd}{1.0}
\pndef{e14/finetune-cifar100-10t/uniform/adamw0.05/shared/n}{5}
\pndef{e14/finetune-cifar100-10t/uniform/adamw0.05/shared/norm}{0.997}
\pndef{e14/finetune-cifar100-10t/uniform/adamw0.05/shared/normsd}{0.000}
\pndef{e14/finetune-cifar100-10t/uniform/adamw0.05/shared/probe}{96.2}
\pndef{e14/finetune-cifar100-10t/uniform/adamw0.05/shared/probeend}{97.8}
\pndef{e14/finetune-cifar100-10t/uniform/adamw0.05/shared/probeendsd}{0.1}
\pndef{e14/finetune-cifar100-10t/uniform/adamw0.05/shared/probefinal}{95.9}
\pndef{e14/finetune-cifar100-10t/uniform/adamw0.05/shared/probefinalsd}{0.1}
\pndef{e14/finetune-cifar100-10t/uniform/adamw0.05/shared/probesd}{0.1}
\pndef{e14/finetune-cifar100-10t/uniform/adamw0.05/shared/rec}{57.3}
\pndef{e14/finetune-cifar100-10t/uniform/adamw0.05/shared/recsd}{3.3}
\pndef{e14/finetune-cifar100-10t/uniform/adamw0.05/shared/restored}{87.5}
\pndef{e14/finetune-cifar100-10t/uniform/adamw0.05/shared/restoredsd}{0.9}
\pndef{e14/finetune-cifar100-10t/uniform/adamw0.05/shared/startnorm}{0.997}
\pndef{e14/finetune-cifar100-10t/uniform/adamw0.05/shared/startnormsd}{0.000}
\pndef{e14/finetune-cifar100-10t/uniform/adamw0.05/shared/til}{88.7}
\pndef{e14/finetune-cifar100-10t/uniform/adamw0.05/shared/tilsd}{0.8}
\pndef{e14/finetune-cifar100-10t/uniform/adamw0.05/shared/val}{88.7}
\pndef{e14/finetune-cifar100-10t/uniform/adamw0.05/shared/valsd}{1.1}
\pndef{e14/frozen-cifar100-10t-cil/er/adam0/shared/acc}{69.1}
\pndef{e14/frozen-cifar100-10t-cil/er/adam0/shared/accsd}{0.3}
\pndef{e14/frozen-cifar100-10t-cil/er/adam0/shared/cil}{69.1}
\pndef{e14/frozen-cifar100-10t-cil/er/adam0/shared/cilsd}{0.3}
\pndef{e14/frozen-cifar100-10t-cil/er/adam0/shared/end}{93.0}
\pndef{e14/frozen-cifar100-10t-cil/er/adam0/shared/endsd}{0.2}
\pndef{e14/frozen-cifar100-10t-cil/er/adam0/shared/erasure}{2.4}
\pndef{e14/frozen-cifar100-10t-cil/er/adam0/shared/erasurepair/ci}{[$+$2.3, $+$2.5]}
\pndef{e14/frozen-cifar100-10t-cil/er/adam0/shared/erasurepair/diff}{$+$2.4}
\pndef{e14/frozen-cifar100-10t-cil/er/adam0/shared/erasurepair/hw}{0.1}
\pndef{e14/frozen-cifar100-10t-cil/er/adam0/shared/erasurepair/n}{10}
\pndef{e14/frozen-cifar100-10t-cil/er/adam0/shared/erasurepair/p}{$<$0.001}
\pndef{e14/frozen-cifar100-10t-cil/er/adam0/shared/erasurepair/wins}{10/10}
\pndef{e14/frozen-cifar100-10t-cil/er/adam0/shared/erasuresd}{0.2}
\pndef{e14/frozen-cifar100-10t-cil/er/adam0/shared/floss}{0.0}
\pndef{e14/frozen-cifar100-10t-cil/er/adam0/shared/flosssd}{0.0}
\pndef{e14/frozen-cifar100-10t-cil/er/adam0/shared/misfit}{-0.6}
\pndef{e14/frozen-cifar100-10t-cil/er/adam0/shared/misfitsd}{0.2}
\pndef{e14/frozen-cifar100-10t-cil/er/adam0/shared/n}{10}
\pndef{e14/frozen-cifar100-10t-cil/er/adam0/shared/norm}{1.858}
\pndef{e14/frozen-cifar100-10t-cil/er/adam0/shared/normsd}{0.009}
\pndef{e14/frozen-cifar100-10t-cil/er/adam0/shared/probe}{95.0}
\pndef{e14/frozen-cifar100-10t-cil/er/adam0/shared/probeend}{94.8}
\pndef{e14/frozen-cifar100-10t-cil/er/adam0/shared/probeendsd}{0.1}
\pndef{e14/frozen-cifar100-10t-cil/er/adam0/shared/probefinal}{94.8}
\pndef{e14/frozen-cifar100-10t-cil/er/adam0/shared/probefinalsd}{0.1}
\pndef{e14/frozen-cifar100-10t-cil/er/adam0/shared/probesd}{0.1}
\pndef{e14/frozen-cifar100-10t-cil/er/adam0/shared/rec}{29.4}
\pndef{e14/frozen-cifar100-10t-cil/er/adam0/shared/recsd}{0.5}
\pndef{e14/frozen-cifar100-10t-cil/er/adam0/shared/restored}{95.4}
\pndef{e14/frozen-cifar100-10t-cil/er/adam0/shared/restoredsd}{0.1}
\pndef{e14/frozen-cifar100-10t-cil/er/adam0/shared/startnorm}{1.000}
\pndef{e14/frozen-cifar100-10t-cil/er/adam0/shared/startnormsd}{0.000}
\pndef{e14/frozen-cifar100-10t-cil/er/adam0/shared/til}{93.4}
\pndef{e14/frozen-cifar100-10t-cil/er/adam0/shared/tilsd}{0.2}
\pndef{e14/frozen-cifar100-10t-cil/er/adam0/shared/val}{69.6}
\pndef{e14/frozen-cifar100-10t-cil/er/adam0/shared/valsd}{0.5}
\pndef{e14/frozen-cifar100-10t-cil/er/adam0/shared_reinit/acc}{69.1}
\pndef{e14/frozen-cifar100-10t-cil/er/adam0/shared_reinit/accsd}{0.3}
\pndef{e14/frozen-cifar100-10t-cil/er/adam0/shared_reinit/cil}{69.1}
\pndef{e14/frozen-cifar100-10t-cil/er/adam0/shared_reinit/cilsd}{0.3}
\pndef{e14/frozen-cifar100-10t-cil/er/adam0/shared_reinit/end}{93.0}
\pndef{e14/frozen-cifar100-10t-cil/er/adam0/shared_reinit/endsd}{0.2}
\pndef{e14/frozen-cifar100-10t-cil/er/adam0/shared_reinit/erasure}{2.4}
\pndef{e14/frozen-cifar100-10t-cil/er/adam0/shared_reinit/erasurepair/ci}{[$+$2.2, $+$2.6]}
\pndef{e14/frozen-cifar100-10t-cil/er/adam0/shared_reinit/erasurepair/diff}{$+$2.4}
\pndef{e14/frozen-cifar100-10t-cil/er/adam0/shared_reinit/erasurepair/hw}{0.2}
\pndef{e14/frozen-cifar100-10t-cil/er/adam0/shared_reinit/erasurepair/n}{10}
\pndef{e14/frozen-cifar100-10t-cil/er/adam0/shared_reinit/erasurepair/p}{$<$0.001}
\pndef{e14/frozen-cifar100-10t-cil/er/adam0/shared_reinit/erasurepair/wins}{10/10}
\pndef{e14/frozen-cifar100-10t-cil/er/adam0/shared_reinit/erasuresd}{0.3}
\pndef{e14/frozen-cifar100-10t-cil/er/adam0/shared_reinit/floss}{0.0}
\pndef{e14/frozen-cifar100-10t-cil/er/adam0/shared_reinit/flosssd}{0.0}
\pndef{e14/frozen-cifar100-10t-cil/er/adam0/shared_reinit/misfit}{-0.6}
\pndef{e14/frozen-cifar100-10t-cil/er/adam0/shared_reinit/misfitsd}{0.2}
\pndef{e14/frozen-cifar100-10t-cil/er/adam0/shared_reinit/n}{10}
\pndef{e14/frozen-cifar100-10t-cil/er/adam0/shared_reinit/norm}{1.857}
\pndef{e14/frozen-cifar100-10t-cil/er/adam0/shared_reinit/normsd}{0.008}
\pndef{e14/frozen-cifar100-10t-cil/er/adam0/shared_reinit/probe}{95.0}
\pndef{e14/frozen-cifar100-10t-cil/er/adam0/shared_reinit/probeend}{94.8}
\pndef{e14/frozen-cifar100-10t-cil/er/adam0/shared_reinit/probeendsd}{0.1}
\pndef{e14/frozen-cifar100-10t-cil/er/adam0/shared_reinit/probefinal}{94.8}
\pndef{e14/frozen-cifar100-10t-cil/er/adam0/shared_reinit/probefinalsd}{0.1}
\pndef{e14/frozen-cifar100-10t-cil/er/adam0/shared_reinit/probesd}{0.1}
\pndef{e14/frozen-cifar100-10t-cil/er/adam0/shared_reinit/rec}{29.3}
\pndef{e14/frozen-cifar100-10t-cil/er/adam0/shared_reinit/recsd}{0.5}
\pndef{e14/frozen-cifar100-10t-cil/er/adam0/shared_reinit/restored}{95.4}
\pndef{e14/frozen-cifar100-10t-cil/er/adam0/shared_reinit/restoredsd}{0.1}
\pndef{e14/frozen-cifar100-10t-cil/er/adam0/shared_reinit/startnorm}{1.000}
\pndef{e14/frozen-cifar100-10t-cil/er/adam0/shared_reinit/startnormsd}{0.000}
\pndef{e14/frozen-cifar100-10t-cil/er/adam0/shared_reinit/til}{93.4}
\pndef{e14/frozen-cifar100-10t-cil/er/adam0/shared_reinit/tilsd}{0.2}
\pndef{e14/frozen-cifar100-10t-cil/er/adam0/shared_reinit/val}{69.6}
\pndef{e14/frozen-cifar100-10t-cil/er/adam0/shared_reinit/valsd}{0.4}
\pndef{e14/frozen-cifar100-10t-cil/er/adaml21e-4/shared/acc}{69.5}
\pndef{e14/frozen-cifar100-10t-cil/er/adaml21e-4/shared/accsd}{0.3}
\pndef{e14/frozen-cifar100-10t-cil/er/adaml21e-4/shared/cil}{69.5}
\pndef{e14/frozen-cifar100-10t-cil/er/adaml21e-4/shared/cilsd}{0.3}
\pndef{e14/frozen-cifar100-10t-cil/er/adaml21e-4/shared/end}{93.1}
\pndef{e14/frozen-cifar100-10t-cil/er/adaml21e-4/shared/endsd}{0.2}
\pndef{e14/frozen-cifar100-10t-cil/er/adaml21e-4/shared/erasure}{2.6}
\pndef{e14/frozen-cifar100-10t-cil/er/adaml21e-4/shared/erasurepair/ci}{[$+$2.4, $+$2.7]}
\pndef{e14/frozen-cifar100-10t-cil/er/adaml21e-4/shared/erasurepair/diff}{$+$2.6}
\pndef{e14/frozen-cifar100-10t-cil/er/adaml21e-4/shared/erasurepair/hw}{0.2}
\pndef{e14/frozen-cifar100-10t-cil/er/adaml21e-4/shared/erasurepair/n}{10}
\pndef{e14/frozen-cifar100-10t-cil/er/adaml21e-4/shared/erasurepair/p}{$<$0.001}
\pndef{e14/frozen-cifar100-10t-cil/er/adaml21e-4/shared/erasurepair/wins}{10/10}
\pndef{e14/frozen-cifar100-10t-cil/er/adaml21e-4/shared/erasuresd}{0.2}
\pndef{e14/frozen-cifar100-10t-cil/er/adaml21e-4/shared/floss}{0.0}
\pndef{e14/frozen-cifar100-10t-cil/er/adaml21e-4/shared/flosssd}{0.0}
\pndef{e14/frozen-cifar100-10t-cil/er/adaml21e-4/shared/misfit}{-0.9}
\pndef{e14/frozen-cifar100-10t-cil/er/adaml21e-4/shared/misfitsd}{0.1}
\pndef{e14/frozen-cifar100-10t-cil/er/adaml21e-4/shared/n}{10}
\pndef{e14/frozen-cifar100-10t-cil/er/adaml21e-4/shared/norm}{2.043}
\pndef{e14/frozen-cifar100-10t-cil/er/adaml21e-4/shared/normsd}{0.007}
\pndef{e14/frozen-cifar100-10t-cil/er/adaml21e-4/shared/probe}{95.0}
\pndef{e14/frozen-cifar100-10t-cil/er/adaml21e-4/shared/probeend}{94.8}
\pndef{e14/frozen-cifar100-10t-cil/er/adaml21e-4/shared/probeendsd}{0.1}
\pndef{e14/frozen-cifar100-10t-cil/er/adaml21e-4/shared/probefinal}{94.8}
\pndef{e14/frozen-cifar100-10t-cil/er/adaml21e-4/shared/probefinalsd}{0.1}
\pndef{e14/frozen-cifar100-10t-cil/er/adaml21e-4/shared/probesd}{0.1}
\pndef{e14/frozen-cifar100-10t-cil/er/adaml21e-4/shared/rec}{29.2}
\pndef{e14/frozen-cifar100-10t-cil/er/adaml21e-4/shared/recsd}{0.4}
\pndef{e14/frozen-cifar100-10t-cil/er/adaml21e-4/shared/restored}{95.7}
\pndef{e14/frozen-cifar100-10t-cil/er/adaml21e-4/shared/restoredsd}{0.1}
\pndef{e14/frozen-cifar100-10t-cil/er/adaml21e-4/shared/startnorm}{0.000}
\pndef{e14/frozen-cifar100-10t-cil/er/adaml21e-4/shared/startnormsd}{0.000}
\pndef{e14/frozen-cifar100-10t-cil/er/adaml21e-4/shared/til}{93.5}
\pndef{e14/frozen-cifar100-10t-cil/er/adaml21e-4/shared/tilsd}{0.2}
\pndef{e14/frozen-cifar100-10t-cil/er/adaml21e-4/shared/val}{69.9}
\pndef{e14/frozen-cifar100-10t-cil/er/adaml21e-4/shared/valsd}{0.4}
\pndef{e14/frozen-cifar100-10t-cil/er/adaml21e-4/shared_reinit/acc}{69.2}
\pndef{e14/frozen-cifar100-10t-cil/er/adaml21e-4/shared_reinit/accsd}{0.3}
\pndef{e14/frozen-cifar100-10t-cil/er/adaml21e-4/shared_reinit/cil}{69.2}
\pndef{e14/frozen-cifar100-10t-cil/er/adaml21e-4/shared_reinit/cilsd}{0.3}
\pndef{e14/frozen-cifar100-10t-cil/er/adaml21e-4/shared_reinit/end}{93.0}
\pndef{e14/frozen-cifar100-10t-cil/er/adaml21e-4/shared_reinit/endsd}{0.2}
\pndef{e14/frozen-cifar100-10t-cil/er/adaml21e-4/shared_reinit/erasure}{2.4}
\pndef{e14/frozen-cifar100-10t-cil/er/adaml21e-4/shared_reinit/erasurepair/ci}{[$+$2.2, $+$2.6]}
\pndef{e14/frozen-cifar100-10t-cil/er/adaml21e-4/shared_reinit/erasurepair/diff}{$+$2.4}
\pndef{e14/frozen-cifar100-10t-cil/er/adaml21e-4/shared_reinit/erasurepair/hw}{0.2}
\pndef{e14/frozen-cifar100-10t-cil/er/adaml21e-4/shared_reinit/erasurepair/n}{10}
\pndef{e14/frozen-cifar100-10t-cil/er/adaml21e-4/shared_reinit/erasurepair/p}{$<$0.001}
\pndef{e14/frozen-cifar100-10t-cil/er/adaml21e-4/shared_reinit/erasurepair/wins}{10/10}
\pndef{e14/frozen-cifar100-10t-cil/er/adaml21e-4/shared_reinit/erasuresd}{0.2}
\pndef{e14/frozen-cifar100-10t-cil/er/adaml21e-4/shared_reinit/floss}{0.0}
\pndef{e14/frozen-cifar100-10t-cil/er/adaml21e-4/shared_reinit/flosssd}{0.0}
\pndef{e14/frozen-cifar100-10t-cil/er/adaml21e-4/shared_reinit/misfit}{-0.6}
\pndef{e14/frozen-cifar100-10t-cil/er/adaml21e-4/shared_reinit/misfitsd}{0.2}
\pndef{e14/frozen-cifar100-10t-cil/er/adaml21e-4/shared_reinit/n}{10}
\pndef{e14/frozen-cifar100-10t-cil/er/adaml21e-4/shared_reinit/norm}{1.824}
\pndef{e14/frozen-cifar100-10t-cil/er/adaml21e-4/shared_reinit/normsd}{0.006}
\pndef{e14/frozen-cifar100-10t-cil/er/adaml21e-4/shared_reinit/probe}{95.0}
\pndef{e14/frozen-cifar100-10t-cil/er/adaml21e-4/shared_reinit/probeend}{94.8}
\pndef{e14/frozen-cifar100-10t-cil/er/adaml21e-4/shared_reinit/probeendsd}{0.1}
\pndef{e14/frozen-cifar100-10t-cil/er/adaml21e-4/shared_reinit/probefinal}{94.8}
\pndef{e14/frozen-cifar100-10t-cil/er/adaml21e-4/shared_reinit/probefinalsd}{0.1}
\pndef{e14/frozen-cifar100-10t-cil/er/adaml21e-4/shared_reinit/probesd}{0.1}
\pndef{e14/frozen-cifar100-10t-cil/er/adaml21e-4/shared_reinit/rec}{29.3}
\pndef{e14/frozen-cifar100-10t-cil/er/adaml21e-4/shared_reinit/recsd}{0.5}
\pndef{e14/frozen-cifar100-10t-cil/er/adaml21e-4/shared_reinit/restored}{95.4}
\pndef{e14/frozen-cifar100-10t-cil/er/adaml21e-4/shared_reinit/restoredsd}{0.1}
\pndef{e14/frozen-cifar100-10t-cil/er/adaml21e-4/shared_reinit/startnorm}{0.000}
\pndef{e14/frozen-cifar100-10t-cil/er/adaml21e-4/shared_reinit/startnormsd}{0.000}
\pndef{e14/frozen-cifar100-10t-cil/er/adaml21e-4/shared_reinit/til}{93.4}
\pndef{e14/frozen-cifar100-10t-cil/er/adaml21e-4/shared_reinit/tilsd}{0.2}
\pndef{e14/frozen-cifar100-10t-cil/er/adaml21e-4/shared_reinit/val}{69.6}
\pndef{e14/frozen-cifar100-10t-cil/er/adaml21e-4/shared_reinit/valsd}{0.4}
\pndef{e14/frozen-cifar100-10t-cil/er/adamw0.05/shared/acc}{69.1}
\pndef{e14/frozen-cifar100-10t-cil/er/adamw0.05/shared/accsd}{0.3}
\pndef{e14/frozen-cifar100-10t-cil/er/adamw0.05/shared/cil}{69.1}
\pndef{e14/frozen-cifar100-10t-cil/er/adamw0.05/shared/cilsd}{0.3}
\pndef{e14/frozen-cifar100-10t-cil/er/adamw0.05/shared/end}{93.0}
\pndef{e14/frozen-cifar100-10t-cil/er/adamw0.05/shared/endsd}{0.2}
\pndef{e14/frozen-cifar100-10t-cil/er/adamw0.05/shared/erasure}{2.4}
\pndef{e14/frozen-cifar100-10t-cil/er/adamw0.05/shared/erasurepair/ci}{[$+$2.3, $+$2.6]}
\pndef{e14/frozen-cifar100-10t-cil/er/adamw0.05/shared/erasurepair/diff}{$+$2.4}
\pndef{e14/frozen-cifar100-10t-cil/er/adamw0.05/shared/erasurepair/hw}{0.1}
\pndef{e14/frozen-cifar100-10t-cil/er/adamw0.05/shared/erasurepair/n}{10}
\pndef{e14/frozen-cifar100-10t-cil/er/adamw0.05/shared/erasurepair/p}{$<$0.001}
\pndef{e14/frozen-cifar100-10t-cil/er/adamw0.05/shared/erasurepair/wins}{10/10}
\pndef{e14/frozen-cifar100-10t-cil/er/adamw0.05/shared/erasuresd}{0.2}
\pndef{e14/frozen-cifar100-10t-cil/er/adamw0.05/shared/floss}{0.0}
\pndef{e14/frozen-cifar100-10t-cil/er/adamw0.05/shared/flosssd}{0.0}
\pndef{e14/frozen-cifar100-10t-cil/er/adamw0.05/shared/misfit}{-0.7}
\pndef{e14/frozen-cifar100-10t-cil/er/adamw0.05/shared/misfitsd}{0.2}
\pndef{e14/frozen-cifar100-10t-cil/er/adamw0.05/shared/n}{10}
\pndef{e14/frozen-cifar100-10t-cil/er/adamw0.05/shared/norm}{1.829}
\pndef{e14/frozen-cifar100-10t-cil/er/adamw0.05/shared/normsd}{0.009}
\pndef{e14/frozen-cifar100-10t-cil/er/adamw0.05/shared/probe}{95.0}
\pndef{e14/frozen-cifar100-10t-cil/er/adamw0.05/shared/probeend}{94.8}
\pndef{e14/frozen-cifar100-10t-cil/er/adamw0.05/shared/probeendsd}{0.1}
\pndef{e14/frozen-cifar100-10t-cil/er/adamw0.05/shared/probefinal}{94.8}
\pndef{e14/frozen-cifar100-10t-cil/er/adamw0.05/shared/probefinalsd}{0.1}
\pndef{e14/frozen-cifar100-10t-cil/er/adamw0.05/shared/probesd}{0.1}
\pndef{e14/frozen-cifar100-10t-cil/er/adamw0.05/shared/rec}{29.4}
\pndef{e14/frozen-cifar100-10t-cil/er/adamw0.05/shared/recsd}{0.5}
\pndef{e14/frozen-cifar100-10t-cil/er/adamw0.05/shared/restored}{95.4}
\pndef{e14/frozen-cifar100-10t-cil/er/adamw0.05/shared/restoredsd}{0.1}
\pndef{e14/frozen-cifar100-10t-cil/er/adamw0.05/shared/startnorm}{0.953}
\pndef{e14/frozen-cifar100-10t-cil/er/adamw0.05/shared/startnormsd}{0.000}
\pndef{e14/frozen-cifar100-10t-cil/er/adamw0.05/shared/til}{93.4}
\pndef{e14/frozen-cifar100-10t-cil/er/adamw0.05/shared/tilsd}{0.2}
\pndef{e14/frozen-cifar100-10t-cil/er/adamw0.05/shared/val}{69.7}
\pndef{e14/frozen-cifar100-10t-cil/er/adamw0.05/shared/valsd}{0.5}
\pndef{e14/frozen-cifar100-10t-cil/er/adamw0.05/shared_reinit/acc}{69.1}
\pndef{e14/frozen-cifar100-10t-cil/er/adamw0.05/shared_reinit/accsd}{0.3}
\pndef{e14/frozen-cifar100-10t-cil/er/adamw0.05/shared_reinit/cil}{69.1}
\pndef{e14/frozen-cifar100-10t-cil/er/adamw0.05/shared_reinit/cilsd}{0.3}
\pndef{e14/frozen-cifar100-10t-cil/er/adamw0.05/shared_reinit/end}{93.0}
\pndef{e14/frozen-cifar100-10t-cil/er/adamw0.05/shared_reinit/endsd}{0.2}
\pndef{e14/frozen-cifar100-10t-cil/er/adamw0.05/shared_reinit/erasure}{2.4}
\pndef{e14/frozen-cifar100-10t-cil/er/adamw0.05/shared_reinit/erasurepair/ci}{[$+$2.2, $+$2.6]}
\pndef{e14/frozen-cifar100-10t-cil/er/adamw0.05/shared_reinit/erasurepair/diff}{$+$2.4}
\pndef{e14/frozen-cifar100-10t-cil/er/adamw0.05/shared_reinit/erasurepair/hw}{0.2}
\pndef{e14/frozen-cifar100-10t-cil/er/adamw0.05/shared_reinit/erasurepair/n}{10}
\pndef{e14/frozen-cifar100-10t-cil/er/adamw0.05/shared_reinit/erasurepair/p}{$<$0.001}
\pndef{e14/frozen-cifar100-10t-cil/er/adamw0.05/shared_reinit/erasurepair/wins}{10/10}
\pndef{e14/frozen-cifar100-10t-cil/er/adamw0.05/shared_reinit/erasuresd}{0.3}
\pndef{e14/frozen-cifar100-10t-cil/er/adamw0.05/shared_reinit/floss}{0.0}
\pndef{e14/frozen-cifar100-10t-cil/er/adamw0.05/shared_reinit/flosssd}{0.0}
\pndef{e14/frozen-cifar100-10t-cil/er/adamw0.05/shared_reinit/misfit}{-0.7}
\pndef{e14/frozen-cifar100-10t-cil/er/adamw0.05/shared_reinit/misfitsd}{0.2}
\pndef{e14/frozen-cifar100-10t-cil/er/adamw0.05/shared_reinit/n}{10}
\pndef{e14/frozen-cifar100-10t-cil/er/adamw0.05/shared_reinit/norm}{1.817}
\pndef{e14/frozen-cifar100-10t-cil/er/adamw0.05/shared_reinit/normsd}{0.008}
\pndef{e14/frozen-cifar100-10t-cil/er/adamw0.05/shared_reinit/probe}{95.0}
\pndef{e14/frozen-cifar100-10t-cil/er/adamw0.05/shared_reinit/probeend}{94.8}
\pndef{e14/frozen-cifar100-10t-cil/er/adamw0.05/shared_reinit/probeendsd}{0.1}
\pndef{e14/frozen-cifar100-10t-cil/er/adamw0.05/shared_reinit/probefinal}{94.8}
\pndef{e14/frozen-cifar100-10t-cil/er/adamw0.05/shared_reinit/probefinalsd}{0.1}
\pndef{e14/frozen-cifar100-10t-cil/er/adamw0.05/shared_reinit/probesd}{0.1}
\pndef{e14/frozen-cifar100-10t-cil/er/adamw0.05/shared_reinit/rec}{29.3}
\pndef{e14/frozen-cifar100-10t-cil/er/adamw0.05/shared_reinit/recsd}{0.5}
\pndef{e14/frozen-cifar100-10t-cil/er/adamw0.05/shared_reinit/restored}{95.4}
\pndef{e14/frozen-cifar100-10t-cil/er/adamw0.05/shared_reinit/restoredsd}{0.1}
\pndef{e14/frozen-cifar100-10t-cil/er/adamw0.05/shared_reinit/startnorm}{0.953}
\pndef{e14/frozen-cifar100-10t-cil/er/adamw0.05/shared_reinit/startnormsd}{0.000}
\pndef{e14/frozen-cifar100-10t-cil/er/adamw0.05/shared_reinit/til}{93.4}
\pndef{e14/frozen-cifar100-10t-cil/er/adamw0.05/shared_reinit/tilsd}{0.2}
\pndef{e14/frozen-cifar100-10t-cil/er/adamw0.05/shared_reinit/val}{69.6}
\pndef{e14/frozen-cifar100-10t-cil/er/adamw0.05/shared_reinit/valsd}{0.4}
\pndef{e14/frozen-cifar100-10t-cil/uniform/adam0/shared/acc}{11.0}
\pndef{e14/frozen-cifar100-10t-cil/uniform/adam0/shared/accsd}{0.2}
\pndef{e14/frozen-cifar100-10t-cil/uniform/adam0/shared/cil}{11.0}
\pndef{e14/frozen-cifar100-10t-cil/uniform/adam0/shared/cilsd}{0.2}
\pndef{e14/frozen-cifar100-10t-cil/uniform/adam0/shared/end}{88.1}
\pndef{e14/frozen-cifar100-10t-cil/uniform/adam0/shared/endsd}{0.7}
\pndef{e14/frozen-cifar100-10t-cil/uniform/adam0/shared/erasure}{7.2}
\pndef{e14/frozen-cifar100-10t-cil/uniform/adam0/shared/erasurepair/ci}{[$+$6.6, $+$7.7]}
\pndef{e14/frozen-cifar100-10t-cil/uniform/adam0/shared/erasurepair/diff}{$+$7.2}
\pndef{e14/frozen-cifar100-10t-cil/uniform/adam0/shared/erasurepair/hw}{0.5}
\pndef{e14/frozen-cifar100-10t-cil/uniform/adam0/shared/erasurepair/n}{10}
\pndef{e14/frozen-cifar100-10t-cil/uniform/adam0/shared/erasurepair/p}{$<$0.001}
\pndef{e14/frozen-cifar100-10t-cil/uniform/adam0/shared/erasurepair/wins}{10/10}
\pndef{e14/frozen-cifar100-10t-cil/uniform/adam0/shared/erasuresd}{0.7}
\pndef{e14/frozen-cifar100-10t-cil/uniform/adam0/shared/floss}{0.0}
\pndef{e14/frozen-cifar100-10t-cil/uniform/adam0/shared/flosssd}{0.0}
\pndef{e14/frozen-cifar100-10t-cil/uniform/adam0/shared/misfit}{-0.5}
\pndef{e14/frozen-cifar100-10t-cil/uniform/adam0/shared/misfitsd}{0.2}
\pndef{e14/frozen-cifar100-10t-cil/uniform/adam0/shared/n}{10}
\pndef{e14/frozen-cifar100-10t-cil/uniform/adam0/shared/norm}{1.598}
\pndef{e14/frozen-cifar100-10t-cil/uniform/adam0/shared/normsd}{0.006}
\pndef{e14/frozen-cifar100-10t-cil/uniform/adam0/shared/probe}{95.0}
\pndef{e14/frozen-cifar100-10t-cil/uniform/adam0/shared/probeend}{94.8}
\pndef{e14/frozen-cifar100-10t-cil/uniform/adam0/shared/probeendsd}{0.1}
\pndef{e14/frozen-cifar100-10t-cil/uniform/adam0/shared/probefinal}{94.8}
\pndef{e14/frozen-cifar100-10t-cil/uniform/adam0/shared/probefinalsd}{0.1}
\pndef{e14/frozen-cifar100-10t-cil/uniform/adam0/shared/probesd}{0.1}
\pndef{e14/frozen-cifar100-10t-cil/uniform/adam0/shared/rec}{98.5}
\pndef{e14/frozen-cifar100-10t-cil/uniform/adam0/shared/recsd}{0.2}
\pndef{e14/frozen-cifar100-10t-cil/uniform/adam0/shared/restored}{95.2}
\pndef{e14/frozen-cifar100-10t-cil/uniform/adam0/shared/restoredsd}{0.1}
\pndef{e14/frozen-cifar100-10t-cil/uniform/adam0/shared/startnorm}{1.000}
\pndef{e14/frozen-cifar100-10t-cil/uniform/adam0/shared/startnormsd}{0.000}
\pndef{e14/frozen-cifar100-10t-cil/uniform/adam0/shared/til}{88.9}
\pndef{e14/frozen-cifar100-10t-cil/uniform/adam0/shared/tilsd}{0.6}
\pndef{e14/frozen-cifar100-10t-cil/uniform/adam0/shared/val}{11.2}
\pndef{e14/frozen-cifar100-10t-cil/uniform/adam0/shared/valsd}{0.2}
\pndef{e14/frozen-cifar100-10t-cil/uniform/adam0/shared_reinit/acc}{11.1}
\pndef{e14/frozen-cifar100-10t-cil/uniform/adam0/shared_reinit/accsd}{0.2}
\pndef{e14/frozen-cifar100-10t-cil/uniform/adam0/shared_reinit/cil}{11.1}
\pndef{e14/frozen-cifar100-10t-cil/uniform/adam0/shared_reinit/cilsd}{0.2}
\pndef{e14/frozen-cifar100-10t-cil/uniform/adam0/shared_reinit/end}{88.4}
\pndef{e14/frozen-cifar100-10t-cil/uniform/adam0/shared_reinit/endsd}{0.4}
\pndef{e14/frozen-cifar100-10t-cil/uniform/adam0/shared_reinit/erasure}{6.8}
\pndef{e14/frozen-cifar100-10t-cil/uniform/adam0/shared_reinit/erasurepair/ci}{[$+$6.6, $+$7.1]}
\pndef{e14/frozen-cifar100-10t-cil/uniform/adam0/shared_reinit/erasurepair/diff}{$+$6.8}
\pndef{e14/frozen-cifar100-10t-cil/uniform/adam0/shared_reinit/erasurepair/hw}{0.3}
\pndef{e14/frozen-cifar100-10t-cil/uniform/adam0/shared_reinit/erasurepair/n}{10}
\pndef{e14/frozen-cifar100-10t-cil/uniform/adam0/shared_reinit/erasurepair/p}{$<$0.001}
\pndef{e14/frozen-cifar100-10t-cil/uniform/adam0/shared_reinit/erasurepair/wins}{10/10}
\pndef{e14/frozen-cifar100-10t-cil/uniform/adam0/shared_reinit/erasuresd}{0.4}
\pndef{e14/frozen-cifar100-10t-cil/uniform/adam0/shared_reinit/floss}{0.0}
\pndef{e14/frozen-cifar100-10t-cil/uniform/adam0/shared_reinit/flosssd}{0.0}
\pndef{e14/frozen-cifar100-10t-cil/uniform/adam0/shared_reinit/misfit}{-0.5}
\pndef{e14/frozen-cifar100-10t-cil/uniform/adam0/shared_reinit/misfitsd}{0.2}
\pndef{e14/frozen-cifar100-10t-cil/uniform/adam0/shared_reinit/n}{10}
\pndef{e14/frozen-cifar100-10t-cil/uniform/adam0/shared_reinit/norm}{1.595}
\pndef{e14/frozen-cifar100-10t-cil/uniform/adam0/shared_reinit/normsd}{0.009}
\pndef{e14/frozen-cifar100-10t-cil/uniform/adam0/shared_reinit/probe}{95.0}
\pndef{e14/frozen-cifar100-10t-cil/uniform/adam0/shared_reinit/probeend}{94.8}
\pndef{e14/frozen-cifar100-10t-cil/uniform/adam0/shared_reinit/probeendsd}{0.1}
\pndef{e14/frozen-cifar100-10t-cil/uniform/adam0/shared_reinit/probefinal}{94.8}
\pndef{e14/frozen-cifar100-10t-cil/uniform/adam0/shared_reinit/probefinalsd}{0.1}
\pndef{e14/frozen-cifar100-10t-cil/uniform/adam0/shared_reinit/probesd}{0.1}
\pndef{e14/frozen-cifar100-10t-cil/uniform/adam0/shared_reinit/rec}{98.5}
\pndef{e14/frozen-cifar100-10t-cil/uniform/adam0/shared_reinit/recsd}{0.2}
\pndef{e14/frozen-cifar100-10t-cil/uniform/adam0/shared_reinit/restored}{95.3}
\pndef{e14/frozen-cifar100-10t-cil/uniform/adam0/shared_reinit/restoredsd}{0.1}
\pndef{e14/frozen-cifar100-10t-cil/uniform/adam0/shared_reinit/startnorm}{1.000}
\pndef{e14/frozen-cifar100-10t-cil/uniform/adam0/shared_reinit/startnormsd}{0.000}
\pndef{e14/frozen-cifar100-10t-cil/uniform/adam0/shared_reinit/til}{89.3}
\pndef{e14/frozen-cifar100-10t-cil/uniform/adam0/shared_reinit/tilsd}{0.4}
\pndef{e14/frozen-cifar100-10t-cil/uniform/adam0/shared_reinit/val}{11.3}
\pndef{e14/frozen-cifar100-10t-cil/uniform/adam0/shared_reinit/valsd}{0.1}
\pndef{e14/frozen-cifar100-10t-cil/uniform/adaml21e-4/shared/acc}{10.9}
\pndef{e14/frozen-cifar100-10t-cil/uniform/adaml21e-4/shared/accsd}{0.1}
\pndef{e14/frozen-cifar100-10t-cil/uniform/adaml21e-4/shared/cil}{10.9}
\pndef{e14/frozen-cifar100-10t-cil/uniform/adaml21e-4/shared/cilsd}{0.1}
\pndef{e14/frozen-cifar100-10t-cil/uniform/adaml21e-4/shared/end}{35.0}
\pndef{e14/frozen-cifar100-10t-cil/uniform/adaml21e-4/shared/endsd}{0.7}
\pndef{e14/frozen-cifar100-10t-cil/uniform/adaml21e-4/shared/erasure}{60.5}
\pndef{e14/frozen-cifar100-10t-cil/uniform/adaml21e-4/shared/erasurepair/ci}{[$+$60.0, $+$61.0]}
\pndef{e14/frozen-cifar100-10t-cil/uniform/adaml21e-4/shared/erasurepair/diff}{$+$60.5}
\pndef{e14/frozen-cifar100-10t-cil/uniform/adaml21e-4/shared/erasurepair/hw}{0.5}
\pndef{e14/frozen-cifar100-10t-cil/uniform/adaml21e-4/shared/erasurepair/n}{10}
\pndef{e14/frozen-cifar100-10t-cil/uniform/adaml21e-4/shared/erasurepair/p}{$<$0.001}
\pndef{e14/frozen-cifar100-10t-cil/uniform/adaml21e-4/shared/erasurepair/wins}{10/10}
\pndef{e14/frozen-cifar100-10t-cil/uniform/adaml21e-4/shared/erasuresd}{0.7}
\pndef{e14/frozen-cifar100-10t-cil/uniform/adaml21e-4/shared/floss}{0.0}
\pndef{e14/frozen-cifar100-10t-cil/uniform/adaml21e-4/shared/flosssd}{0.0}
\pndef{e14/frozen-cifar100-10t-cil/uniform/adaml21e-4/shared/misfit}{-0.8}
\pndef{e14/frozen-cifar100-10t-cil/uniform/adaml21e-4/shared/misfitsd}{0.1}
\pndef{e14/frozen-cifar100-10t-cil/uniform/adaml21e-4/shared/n}{10}
\pndef{e14/frozen-cifar100-10t-cil/uniform/adaml21e-4/shared/norm}{0.576}
\pndef{e14/frozen-cifar100-10t-cil/uniform/adaml21e-4/shared/normsd}{0.002}
\pndef{e14/frozen-cifar100-10t-cil/uniform/adaml21e-4/shared/probe}{95.0}
\pndef{e14/frozen-cifar100-10t-cil/uniform/adaml21e-4/shared/probeend}{94.8}
\pndef{e14/frozen-cifar100-10t-cil/uniform/adaml21e-4/shared/probeendsd}{0.1}
\pndef{e14/frozen-cifar100-10t-cil/uniform/adaml21e-4/shared/probefinal}{94.8}
\pndef{e14/frozen-cifar100-10t-cil/uniform/adaml21e-4/shared/probefinalsd}{0.1}
\pndef{e14/frozen-cifar100-10t-cil/uniform/adaml21e-4/shared/probesd}{0.1}
\pndef{e14/frozen-cifar100-10t-cil/uniform/adaml21e-4/shared/rec}{98.7}
\pndef{e14/frozen-cifar100-10t-cil/uniform/adaml21e-4/shared/recsd}{0.1}
\pndef{e14/frozen-cifar100-10t-cil/uniform/adaml21e-4/shared/restored}{95.5}
\pndef{e14/frozen-cifar100-10t-cil/uniform/adaml21e-4/shared/restoredsd}{0.0}
\pndef{e14/frozen-cifar100-10t-cil/uniform/adaml21e-4/shared/startnorm}{0.000}
\pndef{e14/frozen-cifar100-10t-cil/uniform/adaml21e-4/shared/startnormsd}{0.000}
\pndef{e14/frozen-cifar100-10t-cil/uniform/adaml21e-4/shared/til}{41.2}
\pndef{e14/frozen-cifar100-10t-cil/uniform/adaml21e-4/shared/tilsd}{0.6}
\pndef{e14/frozen-cifar100-10t-cil/uniform/adaml21e-4/shared/val}{11.1}
\pndef{e14/frozen-cifar100-10t-cil/uniform/adaml21e-4/shared/valsd}{0.1}
\pndef{e14/frozen-cifar100-10t-cil/uniform/adaml21e-4/shared_reinit/acc}{11.1}
\pndef{e14/frozen-cifar100-10t-cil/uniform/adaml21e-4/shared_reinit/accsd}{0.2}
\pndef{e14/frozen-cifar100-10t-cil/uniform/adaml21e-4/shared_reinit/cil}{11.1}
\pndef{e14/frozen-cifar100-10t-cil/uniform/adaml21e-4/shared_reinit/cilsd}{0.2}
\pndef{e14/frozen-cifar100-10t-cil/uniform/adaml21e-4/shared_reinit/end}{33.4}
\pndef{e14/frozen-cifar100-10t-cil/uniform/adaml21e-4/shared_reinit/endsd}{1.0}
\pndef{e14/frozen-cifar100-10t-cil/uniform/adaml21e-4/shared_reinit/erasure}{61.9}
\pndef{e14/frozen-cifar100-10t-cil/uniform/adaml21e-4/shared_reinit/erasurepair/ci}{[$+$61.1, $+$62.6]}
\pndef{e14/frozen-cifar100-10t-cil/uniform/adaml21e-4/shared_reinit/erasurepair/diff}{$+$61.9}
\pndef{e14/frozen-cifar100-10t-cil/uniform/adaml21e-4/shared_reinit/erasurepair/hw}{0.7}
\pndef{e14/frozen-cifar100-10t-cil/uniform/adaml21e-4/shared_reinit/erasurepair/n}{10}
\pndef{e14/frozen-cifar100-10t-cil/uniform/adaml21e-4/shared_reinit/erasurepair/p}{$<$0.001}
\pndef{e14/frozen-cifar100-10t-cil/uniform/adaml21e-4/shared_reinit/erasurepair/wins}{10/10}
\pndef{e14/frozen-cifar100-10t-cil/uniform/adaml21e-4/shared_reinit/erasuresd}{1.0}
\pndef{e14/frozen-cifar100-10t-cil/uniform/adaml21e-4/shared_reinit/floss}{0.0}
\pndef{e14/frozen-cifar100-10t-cil/uniform/adaml21e-4/shared_reinit/flosssd}{0.0}
\pndef{e14/frozen-cifar100-10t-cil/uniform/adaml21e-4/shared_reinit/misfit}{-0.5}
\pndef{e14/frozen-cifar100-10t-cil/uniform/adaml21e-4/shared_reinit/misfitsd}{0.2}
\pndef{e14/frozen-cifar100-10t-cil/uniform/adaml21e-4/shared_reinit/n}{10}
\pndef{e14/frozen-cifar100-10t-cil/uniform/adaml21e-4/shared_reinit/norm}{0.525}
\pndef{e14/frozen-cifar100-10t-cil/uniform/adaml21e-4/shared_reinit/normsd}{0.006}
\pndef{e14/frozen-cifar100-10t-cil/uniform/adaml21e-4/shared_reinit/probe}{95.0}
\pndef{e14/frozen-cifar100-10t-cil/uniform/adaml21e-4/shared_reinit/probeend}{94.8}
\pndef{e14/frozen-cifar100-10t-cil/uniform/adaml21e-4/shared_reinit/probeendsd}{0.1}
\pndef{e14/frozen-cifar100-10t-cil/uniform/adaml21e-4/shared_reinit/probefinal}{94.8}
\pndef{e14/frozen-cifar100-10t-cil/uniform/adaml21e-4/shared_reinit/probefinalsd}{0.1}
\pndef{e14/frozen-cifar100-10t-cil/uniform/adaml21e-4/shared_reinit/probesd}{0.1}
\pndef{e14/frozen-cifar100-10t-cil/uniform/adaml21e-4/shared_reinit/rec}{98.5}
\pndef{e14/frozen-cifar100-10t-cil/uniform/adaml21e-4/shared_reinit/recsd}{0.2}
\pndef{e14/frozen-cifar100-10t-cil/uniform/adaml21e-4/shared_reinit/restored}{95.3}
\pndef{e14/frozen-cifar100-10t-cil/uniform/adaml21e-4/shared_reinit/restoredsd}{0.1}
\pndef{e14/frozen-cifar100-10t-cil/uniform/adaml21e-4/shared_reinit/startnorm}{0.000}
\pndef{e14/frozen-cifar100-10t-cil/uniform/adaml21e-4/shared_reinit/startnormsd}{0.000}
\pndef{e14/frozen-cifar100-10t-cil/uniform/adaml21e-4/shared_reinit/til}{39.7}
\pndef{e14/frozen-cifar100-10t-cil/uniform/adaml21e-4/shared_reinit/tilsd}{0.9}
\pndef{e14/frozen-cifar100-10t-cil/uniform/adaml21e-4/shared_reinit/val}{11.3}
\pndef{e14/frozen-cifar100-10t-cil/uniform/adaml21e-4/shared_reinit/valsd}{0.1}
\pndef{e14/frozen-cifar100-10t-cil/uniform/adamw0.05/shared/acc}{11.0}
\pndef{e14/frozen-cifar100-10t-cil/uniform/adamw0.05/shared/accsd}{0.2}
\pndef{e14/frozen-cifar100-10t-cil/uniform/adamw0.05/shared/cil}{11.0}
\pndef{e14/frozen-cifar100-10t-cil/uniform/adamw0.05/shared/cilsd}{0.2}
\pndef{e14/frozen-cifar100-10t-cil/uniform/adamw0.05/shared/end}{88.1}
\pndef{e14/frozen-cifar100-10t-cil/uniform/adamw0.05/shared/endsd}{0.7}
\pndef{e14/frozen-cifar100-10t-cil/uniform/adamw0.05/shared/erasure}{7.1}
\pndef{e14/frozen-cifar100-10t-cil/uniform/adamw0.05/shared/erasurepair/ci}{[$+$6.6, $+$7.6]}
\pndef{e14/frozen-cifar100-10t-cil/uniform/adamw0.05/shared/erasurepair/diff}{$+$7.1}
\pndef{e14/frozen-cifar100-10t-cil/uniform/adamw0.05/shared/erasurepair/hw}{0.5}
\pndef{e14/frozen-cifar100-10t-cil/uniform/adamw0.05/shared/erasurepair/n}{10}
\pndef{e14/frozen-cifar100-10t-cil/uniform/adamw0.05/shared/erasurepair/p}{$<$0.001}
\pndef{e14/frozen-cifar100-10t-cil/uniform/adamw0.05/shared/erasurepair/wins}{10/10}
\pndef{e14/frozen-cifar100-10t-cil/uniform/adamw0.05/shared/erasuresd}{0.7}
\pndef{e14/frozen-cifar100-10t-cil/uniform/adamw0.05/shared/floss}{0.0}
\pndef{e14/frozen-cifar100-10t-cil/uniform/adamw0.05/shared/flosssd}{0.0}
\pndef{e14/frozen-cifar100-10t-cil/uniform/adamw0.05/shared/misfit}{-0.5}
\pndef{e14/frozen-cifar100-10t-cil/uniform/adamw0.05/shared/misfitsd}{0.2}
\pndef{e14/frozen-cifar100-10t-cil/uniform/adamw0.05/shared/n}{10}
\pndef{e14/frozen-cifar100-10t-cil/uniform/adamw0.05/shared/norm}{1.577}
\pndef{e14/frozen-cifar100-10t-cil/uniform/adamw0.05/shared/normsd}{0.006}
\pndef{e14/frozen-cifar100-10t-cil/uniform/adamw0.05/shared/probe}{95.0}
\pndef{e14/frozen-cifar100-10t-cil/uniform/adamw0.05/shared/probeend}{94.8}
\pndef{e14/frozen-cifar100-10t-cil/uniform/adamw0.05/shared/probeendsd}{0.1}
\pndef{e14/frozen-cifar100-10t-cil/uniform/adamw0.05/shared/probefinal}{94.8}
\pndef{e14/frozen-cifar100-10t-cil/uniform/adamw0.05/shared/probefinalsd}{0.1}
\pndef{e14/frozen-cifar100-10t-cil/uniform/adamw0.05/shared/probesd}{0.1}
\pndef{e14/frozen-cifar100-10t-cil/uniform/adamw0.05/shared/rec}{98.6}
\pndef{e14/frozen-cifar100-10t-cil/uniform/adamw0.05/shared/recsd}{0.2}
\pndef{e14/frozen-cifar100-10t-cil/uniform/adamw0.05/shared/restored}{95.3}
\pndef{e14/frozen-cifar100-10t-cil/uniform/adamw0.05/shared/restoredsd}{0.1}
\pndef{e14/frozen-cifar100-10t-cil/uniform/adamw0.05/shared/startnorm}{0.953}
\pndef{e14/frozen-cifar100-10t-cil/uniform/adamw0.05/shared/startnormsd}{0.000}
\pndef{e14/frozen-cifar100-10t-cil/uniform/adamw0.05/shared/til}{89.0}
\pndef{e14/frozen-cifar100-10t-cil/uniform/adamw0.05/shared/tilsd}{0.6}
\pndef{e14/frozen-cifar100-10t-cil/uniform/adamw0.05/shared/val}{11.1}
\pndef{e14/frozen-cifar100-10t-cil/uniform/adamw0.05/shared/valsd}{0.2}
\pndef{e14/frozen-cifar100-10t-cil/uniform/adamw0.05/shared_reinit/acc}{11.0}
\pndef{e14/frozen-cifar100-10t-cil/uniform/adamw0.05/shared_reinit/accsd}{0.2}
\pndef{e14/frozen-cifar100-10t-cil/uniform/adamw0.05/shared_reinit/cil}{11.0}
\pndef{e14/frozen-cifar100-10t-cil/uniform/adamw0.05/shared_reinit/cilsd}{0.2}
\pndef{e14/frozen-cifar100-10t-cil/uniform/adamw0.05/shared_reinit/end}{88.4}
\pndef{e14/frozen-cifar100-10t-cil/uniform/adamw0.05/shared_reinit/endsd}{0.4}
\pndef{e14/frozen-cifar100-10t-cil/uniform/adamw0.05/shared_reinit/erasure}{6.9}
\pndef{e14/frozen-cifar100-10t-cil/uniform/adamw0.05/shared_reinit/erasurepair/ci}{[$+$6.6, $+$7.2]}
\pndef{e14/frozen-cifar100-10t-cil/uniform/adamw0.05/shared_reinit/erasurepair/diff}{$+$6.9}
\pndef{e14/frozen-cifar100-10t-cil/uniform/adamw0.05/shared_reinit/erasurepair/hw}{0.3}
\pndef{e14/frozen-cifar100-10t-cil/uniform/adamw0.05/shared_reinit/erasurepair/n}{10}
\pndef{e14/frozen-cifar100-10t-cil/uniform/adamw0.05/shared_reinit/erasurepair/p}{$<$0.001}
\pndef{e14/frozen-cifar100-10t-cil/uniform/adamw0.05/shared_reinit/erasurepair/wins}{10/10}
\pndef{e14/frozen-cifar100-10t-cil/uniform/adamw0.05/shared_reinit/erasuresd}{0.4}
\pndef{e14/frozen-cifar100-10t-cil/uniform/adamw0.05/shared_reinit/floss}{0.0}
\pndef{e14/frozen-cifar100-10t-cil/uniform/adamw0.05/shared_reinit/flosssd}{0.0}
\pndef{e14/frozen-cifar100-10t-cil/uniform/adamw0.05/shared_reinit/misfit}{-0.5}
\pndef{e14/frozen-cifar100-10t-cil/uniform/adamw0.05/shared_reinit/misfitsd}{0.2}
\pndef{e14/frozen-cifar100-10t-cil/uniform/adamw0.05/shared_reinit/n}{10}
\pndef{e14/frozen-cifar100-10t-cil/uniform/adamw0.05/shared_reinit/norm}{1.566}
\pndef{e14/frozen-cifar100-10t-cil/uniform/adamw0.05/shared_reinit/normsd}{0.009}
\pndef{e14/frozen-cifar100-10t-cil/uniform/adamw0.05/shared_reinit/probe}{95.0}
\pndef{e14/frozen-cifar100-10t-cil/uniform/adamw0.05/shared_reinit/probeend}{94.8}
\pndef{e14/frozen-cifar100-10t-cil/uniform/adamw0.05/shared_reinit/probeendsd}{0.1}
\pndef{e14/frozen-cifar100-10t-cil/uniform/adamw0.05/shared_reinit/probefinal}{94.8}
\pndef{e14/frozen-cifar100-10t-cil/uniform/adamw0.05/shared_reinit/probefinalsd}{0.1}
\pndef{e14/frozen-cifar100-10t-cil/uniform/adamw0.05/shared_reinit/probesd}{0.1}
\pndef{e14/frozen-cifar100-10t-cil/uniform/adamw0.05/shared_reinit/rec}{98.6}
\pndef{e14/frozen-cifar100-10t-cil/uniform/adamw0.05/shared_reinit/recsd}{0.2}
\pndef{e14/frozen-cifar100-10t-cil/uniform/adamw0.05/shared_reinit/restored}{95.3}
\pndef{e14/frozen-cifar100-10t-cil/uniform/adamw0.05/shared_reinit/restoredsd}{0.1}
\pndef{e14/frozen-cifar100-10t-cil/uniform/adamw0.05/shared_reinit/startnorm}{0.953}
\pndef{e14/frozen-cifar100-10t-cil/uniform/adamw0.05/shared_reinit/startnormsd}{0.000}
\pndef{e14/frozen-cifar100-10t-cil/uniform/adamw0.05/shared_reinit/til}{89.2}
\pndef{e14/frozen-cifar100-10t-cil/uniform/adamw0.05/shared_reinit/tilsd}{0.3}
\pndef{e14/frozen-cifar100-10t-cil/uniform/adamw0.05/shared_reinit/val}{11.2}
\pndef{e14/frozen-cifar100-10t-cil/uniform/adamw0.05/shared_reinit/valsd}{0.1}
\pndef{e14/frozen-cifar100-10t-keep/er/adam0/shared/acc}{95.0}
\pndef{e14/frozen-cifar100-10t-keep/er/adam0/shared/accsd}{0.1}
\pndef{e14/frozen-cifar100-10t-keep/er/adam0/shared/cil}{70.5}
\pndef{e14/frozen-cifar100-10t-keep/er/adam0/shared/cilsd}{0.2}
\pndef{e14/frozen-cifar100-10t-keep/er/adam0/shared/end}{94.9}
\pndef{e14/frozen-cifar100-10t-keep/er/adam0/shared/endsd}{0.2}
\pndef{e14/frozen-cifar100-10t-keep/er/adam0/shared/erasure}{0.4}
\pndef{e14/frozen-cifar100-10t-keep/er/adam0/shared/erasurepair/ci}{[$+$0.2, $+$0.5]}
\pndef{e14/frozen-cifar100-10t-keep/er/adam0/shared/erasurepair/diff}{$+$0.4}
\pndef{e14/frozen-cifar100-10t-keep/er/adam0/shared/erasurepair/hw}{0.1}
\pndef{e14/frozen-cifar100-10t-keep/er/adam0/shared/erasurepair/n}{10}
\pndef{e14/frozen-cifar100-10t-keep/er/adam0/shared/erasurepair/p}{$<$0.001}
\pndef{e14/frozen-cifar100-10t-keep/er/adam0/shared/erasurepair/wins}{10/10}
\pndef{e14/frozen-cifar100-10t-keep/er/adam0/shared/erasuresd}{0.2}
\pndef{e14/frozen-cifar100-10t-keep/er/adam0/shared/floss}{0.0}
\pndef{e14/frozen-cifar100-10t-keep/er/adam0/shared/flosssd}{0.0}
\pndef{e14/frozen-cifar100-10t-keep/er/adam0/shared/misfit}{-0.5}
\pndef{e14/frozen-cifar100-10t-keep/er/adam0/shared/misfitsd}{0.1}
\pndef{e14/frozen-cifar100-10t-keep/er/adam0/shared/n}{10}
\pndef{e14/frozen-cifar100-10t-keep/er/adam0/shared/norm}{1.103}
\pndef{e14/frozen-cifar100-10t-keep/er/adam0/shared/normsd}{0.001}
\pndef{e14/frozen-cifar100-10t-keep/er/adam0/shared/probe}{95.0}
\pndef{e14/frozen-cifar100-10t-keep/er/adam0/shared/probeend}{94.8}
\pndef{e14/frozen-cifar100-10t-keep/er/adam0/shared/probeendsd}{0.1}
\pndef{e14/frozen-cifar100-10t-keep/er/adam0/shared/probefinal}{94.8}
\pndef{e14/frozen-cifar100-10t-keep/er/adam0/shared/probefinalsd}{0.1}
\pndef{e14/frozen-cifar100-10t-keep/er/adam0/shared/probesd}{0.1}
\pndef{e14/frozen-cifar100-10t-keep/er/adam0/shared/rec}{12.2}
\pndef{e14/frozen-cifar100-10t-keep/er/adam0/shared/recsd}{1.2}
\pndef{e14/frozen-cifar100-10t-keep/er/adam0/shared/restored}{95.2}
\pndef{e14/frozen-cifar100-10t-keep/er/adam0/shared/restoredsd}{0.1}
\pndef{e14/frozen-cifar100-10t-keep/er/adam0/shared/startnorm}{1.000}
\pndef{e14/frozen-cifar100-10t-keep/er/adam0/shared/startnormsd}{0.000}
\pndef{e14/frozen-cifar100-10t-keep/er/adam0/shared/til}{95.0}
\pndef{e14/frozen-cifar100-10t-keep/er/adam0/shared/tilsd}{0.1}
\pndef{e14/frozen-cifar100-10t-keep/er/adam0/shared/val}{95.2}
\pndef{e14/frozen-cifar100-10t-keep/er/adam0/shared/valsd}{0.1}
\pndef{e14/frozen-cifar100-10t-keep/er/adaml21e-4/shared/acc}{95.1}
\pndef{e14/frozen-cifar100-10t-keep/er/adaml21e-4/shared/accsd}{0.1}
\pndef{e14/frozen-cifar100-10t-keep/er/adaml21e-4/shared/cil}{70.9}
\pndef{e14/frozen-cifar100-10t-keep/er/adaml21e-4/shared/cilsd}{0.3}
\pndef{e14/frozen-cifar100-10t-keep/er/adaml21e-4/shared/end}{95.0}
\pndef{e14/frozen-cifar100-10t-keep/er/adaml21e-4/shared/endsd}{0.1}
\pndef{e14/frozen-cifar100-10t-keep/er/adaml21e-4/shared/erasure}{0.4}
\pndef{e14/frozen-cifar100-10t-keep/er/adaml21e-4/shared/erasurepair/ci}{[$+$0.3, $+$0.5]}
\pndef{e14/frozen-cifar100-10t-keep/er/adaml21e-4/shared/erasurepair/diff}{$+$0.4}
\pndef{e14/frozen-cifar100-10t-keep/er/adaml21e-4/shared/erasurepair/hw}{0.1}
\pndef{e14/frozen-cifar100-10t-keep/er/adaml21e-4/shared/erasurepair/n}{10}
\pndef{e14/frozen-cifar100-10t-keep/er/adaml21e-4/shared/erasurepair/p}{$<$0.001}
\pndef{e14/frozen-cifar100-10t-keep/er/adaml21e-4/shared/erasurepair/wins}{10/10}
\pndef{e14/frozen-cifar100-10t-keep/er/adaml21e-4/shared/erasuresd}{0.1}
\pndef{e14/frozen-cifar100-10t-keep/er/adaml21e-4/shared/floss}{0.0}
\pndef{e14/frozen-cifar100-10t-keep/er/adaml21e-4/shared/flosssd}{0.0}
\pndef{e14/frozen-cifar100-10t-keep/er/adaml21e-4/shared/misfit}{-0.6}
\pndef{e14/frozen-cifar100-10t-keep/er/adaml21e-4/shared/misfitsd}{0.2}
\pndef{e14/frozen-cifar100-10t-keep/er/adaml21e-4/shared/n}{10}
\pndef{e14/frozen-cifar100-10t-keep/er/adaml21e-4/shared/norm}{1.087}
\pndef{e14/frozen-cifar100-10t-keep/er/adaml21e-4/shared/normsd}{0.002}
\pndef{e14/frozen-cifar100-10t-keep/er/adaml21e-4/shared/probe}{95.0}
\pndef{e14/frozen-cifar100-10t-keep/er/adaml21e-4/shared/probeend}{94.8}
\pndef{e14/frozen-cifar100-10t-keep/er/adaml21e-4/shared/probeendsd}{0.1}
\pndef{e14/frozen-cifar100-10t-keep/er/adaml21e-4/shared/probefinal}{94.8}
\pndef{e14/frozen-cifar100-10t-keep/er/adaml21e-4/shared/probefinalsd}{0.1}
\pndef{e14/frozen-cifar100-10t-keep/er/adaml21e-4/shared/probesd}{0.1}
\pndef{e14/frozen-cifar100-10t-keep/er/adaml21e-4/shared/rec}{13.1}
\pndef{e14/frozen-cifar100-10t-keep/er/adaml21e-4/shared/recsd}{1.0}
\pndef{e14/frozen-cifar100-10t-keep/er/adaml21e-4/shared/restored}{95.3}
\pndef{e14/frozen-cifar100-10t-keep/er/adaml21e-4/shared/restoredsd}{0.1}
\pndef{e14/frozen-cifar100-10t-keep/er/adaml21e-4/shared/startnorm}{0.000}
\pndef{e14/frozen-cifar100-10t-keep/er/adaml21e-4/shared/startnormsd}{0.000}
\pndef{e14/frozen-cifar100-10t-keep/er/adaml21e-4/shared/til}{95.1}
\pndef{e14/frozen-cifar100-10t-keep/er/adaml21e-4/shared/tilsd}{0.1}
\pndef{e14/frozen-cifar100-10t-keep/er/adaml21e-4/shared/val}{95.3}
\pndef{e14/frozen-cifar100-10t-keep/er/adaml21e-4/shared/valsd}{0.1}
\pndef{e14/frozen-cifar100-10t-keep/er/adamw0.05/shared/acc}{95.0}
\pndef{e14/frozen-cifar100-10t-keep/er/adamw0.05/shared/accsd}{0.1}
\pndef{e14/frozen-cifar100-10t-keep/er/adamw0.05/shared/cil}{69.9}
\pndef{e14/frozen-cifar100-10t-keep/er/adamw0.05/shared/cilsd}{0.3}
\pndef{e14/frozen-cifar100-10t-keep/er/adamw0.05/shared/end}{94.9}
\pndef{e14/frozen-cifar100-10t-keep/er/adamw0.05/shared/endsd}{0.2}
\pndef{e14/frozen-cifar100-10t-keep/er/adamw0.05/shared/erasure}{0.4}
\pndef{e14/frozen-cifar100-10t-keep/er/adamw0.05/shared/erasurepair/ci}{[$+$0.3, $+$0.5]}
\pndef{e14/frozen-cifar100-10t-keep/er/adamw0.05/shared/erasurepair/diff}{$+$0.4}
\pndef{e14/frozen-cifar100-10t-keep/er/adamw0.05/shared/erasurepair/hw}{0.1}
\pndef{e14/frozen-cifar100-10t-keep/er/adamw0.05/shared/erasurepair/n}{10}
\pndef{e14/frozen-cifar100-10t-keep/er/adamw0.05/shared/erasurepair/p}{$<$0.001}
\pndef{e14/frozen-cifar100-10t-keep/er/adamw0.05/shared/erasurepair/wins}{10/10}
\pndef{e14/frozen-cifar100-10t-keep/er/adamw0.05/shared/erasuresd}{0.2}
\pndef{e14/frozen-cifar100-10t-keep/er/adamw0.05/shared/floss}{0.0}
\pndef{e14/frozen-cifar100-10t-keep/er/adamw0.05/shared/flosssd}{0.0}
\pndef{e14/frozen-cifar100-10t-keep/er/adamw0.05/shared/misfit}{-0.5}
\pndef{e14/frozen-cifar100-10t-keep/er/adamw0.05/shared/misfitsd}{0.1}
\pndef{e14/frozen-cifar100-10t-keep/er/adamw0.05/shared/n}{10}
\pndef{e14/frozen-cifar100-10t-keep/er/adamw0.05/shared/norm}{1.059}
\pndef{e14/frozen-cifar100-10t-keep/er/adamw0.05/shared/normsd}{0.002}
\pndef{e14/frozen-cifar100-10t-keep/er/adamw0.05/shared/probe}{95.0}
\pndef{e14/frozen-cifar100-10t-keep/er/adamw0.05/shared/probeend}{94.8}
\pndef{e14/frozen-cifar100-10t-keep/er/adamw0.05/shared/probeendsd}{0.1}
\pndef{e14/frozen-cifar100-10t-keep/er/adamw0.05/shared/probefinal}{94.8}
\pndef{e14/frozen-cifar100-10t-keep/er/adamw0.05/shared/probefinalsd}{0.1}
\pndef{e14/frozen-cifar100-10t-keep/er/adamw0.05/shared/probesd}{0.1}
\pndef{e14/frozen-cifar100-10t-keep/er/adamw0.05/shared/rec}{13.4}
\pndef{e14/frozen-cifar100-10t-keep/er/adamw0.05/shared/recsd}{1.2}
\pndef{e14/frozen-cifar100-10t-keep/er/adamw0.05/shared/restored}{95.2}
\pndef{e14/frozen-cifar100-10t-keep/er/adamw0.05/shared/restoredsd}{0.1}
\pndef{e14/frozen-cifar100-10t-keep/er/adamw0.05/shared/startnorm}{0.953}
\pndef{e14/frozen-cifar100-10t-keep/er/adamw0.05/shared/startnormsd}{0.000}
\pndef{e14/frozen-cifar100-10t-keep/er/adamw0.05/shared/til}{95.0}
\pndef{e14/frozen-cifar100-10t-keep/er/adamw0.05/shared/tilsd}{0.1}
\pndef{e14/frozen-cifar100-10t-keep/er/adamw0.05/shared/val}{95.2}
\pndef{e14/frozen-cifar100-10t-keep/er/adamw0.05/shared/valsd}{0.2}
\pndef{e14/frozen-cifar100-10t-keep/uniform/adam0/shared/acc}{95.2}
\pndef{e14/frozen-cifar100-10t-keep/uniform/adam0/shared/accsd}{0.1}
\pndef{e14/frozen-cifar100-10t-keep/uniform/adam0/shared/cil}{67.0}
\pndef{e14/frozen-cifar100-10t-keep/uniform/adam0/shared/cilsd}{0.4}
\pndef{e14/frozen-cifar100-10t-keep/uniform/adam0/shared/end}{95.1}
\pndef{e14/frozen-cifar100-10t-keep/uniform/adam0/shared/endsd}{0.1}
\pndef{e14/frozen-cifar100-10t-keep/uniform/adam0/shared/erasure}{0.1}
\pndef{e14/frozen-cifar100-10t-keep/uniform/adam0/shared/erasurepair/ci}{[$+$0.1, $+$0.2]}
\pndef{e14/frozen-cifar100-10t-keep/uniform/adam0/shared/erasurepair/diff}{$+$0.1}
\pndef{e14/frozen-cifar100-10t-keep/uniform/adam0/shared/erasurepair/hw}{0.1}
\pndef{e14/frozen-cifar100-10t-keep/uniform/adam0/shared/erasurepair/n}{10}
\pndef{e14/frozen-cifar100-10t-keep/uniform/adam0/shared/erasurepair/p}{0.001}
\pndef{e14/frozen-cifar100-10t-keep/uniform/adam0/shared/erasurepair/wins}{9/10}
\pndef{e14/frozen-cifar100-10t-keep/uniform/adam0/shared/erasuresd}{0.1}
\pndef{e14/frozen-cifar100-10t-keep/uniform/adam0/shared/floss}{0.0}
\pndef{e14/frozen-cifar100-10t-keep/uniform/adam0/shared/flosssd}{0.0}
\pndef{e14/frozen-cifar100-10t-keep/uniform/adam0/shared/misfit}{-0.5}
\pndef{e14/frozen-cifar100-10t-keep/uniform/adam0/shared/misfitsd}{0.1}
\pndef{e14/frozen-cifar100-10t-keep/uniform/adam0/shared/n}{10}
\pndef{e14/frozen-cifar100-10t-keep/uniform/adam0/shared/norm}{1.006}
\pndef{e14/frozen-cifar100-10t-keep/uniform/adam0/shared/normsd}{0.000}
\pndef{e14/frozen-cifar100-10t-keep/uniform/adam0/shared/probe}{95.0}
\pndef{e14/frozen-cifar100-10t-keep/uniform/adam0/shared/probeend}{94.8}
\pndef{e14/frozen-cifar100-10t-keep/uniform/adam0/shared/probeendsd}{0.1}
\pndef{e14/frozen-cifar100-10t-keep/uniform/adam0/shared/probefinal}{94.8}
\pndef{e14/frozen-cifar100-10t-keep/uniform/adam0/shared/probefinalsd}{0.1}
\pndef{e14/frozen-cifar100-10t-keep/uniform/adam0/shared/probesd}{0.1}
\pndef{e14/frozen-cifar100-10t-keep/uniform/adam0/shared/rec}{14.7}
\pndef{e14/frozen-cifar100-10t-keep/uniform/adam0/shared/recsd}{1.3}
\pndef{e14/frozen-cifar100-10t-keep/uniform/adam0/shared/restored}{95.2}
\pndef{e14/frozen-cifar100-10t-keep/uniform/adam0/shared/restoredsd}{0.1}
\pndef{e14/frozen-cifar100-10t-keep/uniform/adam0/shared/startnorm}{1.000}
\pndef{e14/frozen-cifar100-10t-keep/uniform/adam0/shared/startnormsd}{0.000}
\pndef{e14/frozen-cifar100-10t-keep/uniform/adam0/shared/til}{95.2}
\pndef{e14/frozen-cifar100-10t-keep/uniform/adam0/shared/tilsd}{0.1}
\pndef{e14/frozen-cifar100-10t-keep/uniform/adam0/shared/val}{95.4}
\pndef{e14/frozen-cifar100-10t-keep/uniform/adam0/shared/valsd}{0.2}
\pndef{e14/frozen-cifar100-10t-keep/uniform/adaml21e-4/shared/acc}{95.3}
\pndef{e14/frozen-cifar100-10t-keep/uniform/adaml21e-4/shared/accsd}{0.1}
\pndef{e14/frozen-cifar100-10t-keep/uniform/adaml21e-4/shared/cil}{67.1}
\pndef{e14/frozen-cifar100-10t-keep/uniform/adaml21e-4/shared/cilsd}{0.5}
\pndef{e14/frozen-cifar100-10t-keep/uniform/adaml21e-4/shared/end}{95.2}
\pndef{e14/frozen-cifar100-10t-keep/uniform/adaml21e-4/shared/endsd}{0.1}
\pndef{e14/frozen-cifar100-10t-keep/uniform/adaml21e-4/shared/erasure}{0.1}
\pndef{e14/frozen-cifar100-10t-keep/uniform/adaml21e-4/shared/erasurepair/ci}{[$+$0.1, $+$0.2]}
\pndef{e14/frozen-cifar100-10t-keep/uniform/adaml21e-4/shared/erasurepair/diff}{$+$0.1}
\pndef{e14/frozen-cifar100-10t-keep/uniform/adaml21e-4/shared/erasurepair/hw}{0.1}
\pndef{e14/frozen-cifar100-10t-keep/uniform/adaml21e-4/shared/erasurepair/n}{10}
\pndef{e14/frozen-cifar100-10t-keep/uniform/adaml21e-4/shared/erasurepair/p}{0.004}
\pndef{e14/frozen-cifar100-10t-keep/uniform/adaml21e-4/shared/erasurepair/wins}{8/10}
\pndef{e14/frozen-cifar100-10t-keep/uniform/adaml21e-4/shared/erasuresd}{0.1}
\pndef{e14/frozen-cifar100-10t-keep/uniform/adaml21e-4/shared/floss}{0.0}
\pndef{e14/frozen-cifar100-10t-keep/uniform/adaml21e-4/shared/flosssd}{0.0}
\pndef{e14/frozen-cifar100-10t-keep/uniform/adaml21e-4/shared/misfit}{-0.6}
\pndef{e14/frozen-cifar100-10t-keep/uniform/adaml21e-4/shared/misfitsd}{0.2}
\pndef{e14/frozen-cifar100-10t-keep/uniform/adaml21e-4/shared/n}{10}
\pndef{e14/frozen-cifar100-10t-keep/uniform/adaml21e-4/shared/norm}{0.981}
\pndef{e14/frozen-cifar100-10t-keep/uniform/adaml21e-4/shared/normsd}{0.000}
\pndef{e14/frozen-cifar100-10t-keep/uniform/adaml21e-4/shared/probe}{95.0}
\pndef{e14/frozen-cifar100-10t-keep/uniform/adaml21e-4/shared/probeend}{94.8}
\pndef{e14/frozen-cifar100-10t-keep/uniform/adaml21e-4/shared/probeendsd}{0.1}
\pndef{e14/frozen-cifar100-10t-keep/uniform/adaml21e-4/shared/probefinal}{94.8}
\pndef{e14/frozen-cifar100-10t-keep/uniform/adaml21e-4/shared/probefinalsd}{0.1}
\pndef{e14/frozen-cifar100-10t-keep/uniform/adaml21e-4/shared/probesd}{0.1}
\pndef{e14/frozen-cifar100-10t-keep/uniform/adaml21e-4/shared/rec}{15.8}
\pndef{e14/frozen-cifar100-10t-keep/uniform/adaml21e-4/shared/recsd}{1.2}
\pndef{e14/frozen-cifar100-10t-keep/uniform/adaml21e-4/shared/restored}{95.3}
\pndef{e14/frozen-cifar100-10t-keep/uniform/adaml21e-4/shared/restoredsd}{0.1}
\pndef{e14/frozen-cifar100-10t-keep/uniform/adaml21e-4/shared/startnorm}{0.000}
\pndef{e14/frozen-cifar100-10t-keep/uniform/adaml21e-4/shared/startnormsd}{0.000}
\pndef{e14/frozen-cifar100-10t-keep/uniform/adaml21e-4/shared/til}{95.3}
\pndef{e14/frozen-cifar100-10t-keep/uniform/adaml21e-4/shared/tilsd}{0.1}
\pndef{e14/frozen-cifar100-10t-keep/uniform/adaml21e-4/shared/val}{95.3}
\pndef{e14/frozen-cifar100-10t-keep/uniform/adaml21e-4/shared/valsd}{0.2}
\pndef{e14/frozen-cifar100-10t-keep/uniform/adamw0.05/shared/acc}{95.3}
\pndef{e14/frozen-cifar100-10t-keep/uniform/adamw0.05/shared/accsd}{0.1}
\pndef{e14/frozen-cifar100-10t-keep/uniform/adamw0.05/shared/cil}{65.7}
\pndef{e14/frozen-cifar100-10t-keep/uniform/adamw0.05/shared/cilsd}{0.5}
\pndef{e14/frozen-cifar100-10t-keep/uniform/adamw0.05/shared/end}{95.1}
\pndef{e14/frozen-cifar100-10t-keep/uniform/adamw0.05/shared/endsd}{0.1}
\pndef{e14/frozen-cifar100-10t-keep/uniform/adamw0.05/shared/erasure}{0.1}
\pndef{e14/frozen-cifar100-10t-keep/uniform/adamw0.05/shared/erasurepair/ci}{[$+$0.1, $+$0.2]}
\pndef{e14/frozen-cifar100-10t-keep/uniform/adamw0.05/shared/erasurepair/diff}{$+$0.1}
\pndef{e14/frozen-cifar100-10t-keep/uniform/adamw0.05/shared/erasurepair/hw}{0.1}
\pndef{e14/frozen-cifar100-10t-keep/uniform/adamw0.05/shared/erasurepair/n}{10}
\pndef{e14/frozen-cifar100-10t-keep/uniform/adamw0.05/shared/erasurepair/p}{0.002}
\pndef{e14/frozen-cifar100-10t-keep/uniform/adamw0.05/shared/erasurepair/wins}{9/10}
\pndef{e14/frozen-cifar100-10t-keep/uniform/adamw0.05/shared/erasuresd}{0.1}
\pndef{e14/frozen-cifar100-10t-keep/uniform/adamw0.05/shared/floss}{0.0}
\pndef{e14/frozen-cifar100-10t-keep/uniform/adamw0.05/shared/flosssd}{0.0}
\pndef{e14/frozen-cifar100-10t-keep/uniform/adamw0.05/shared/misfit}{-0.5}
\pndef{e14/frozen-cifar100-10t-keep/uniform/adamw0.05/shared/misfitsd}{0.1}
\pndef{e14/frozen-cifar100-10t-keep/uniform/adamw0.05/shared/n}{10}
\pndef{e14/frozen-cifar100-10t-keep/uniform/adamw0.05/shared/norm}{0.959}
\pndef{e14/frozen-cifar100-10t-keep/uniform/adamw0.05/shared/normsd}{0.000}
\pndef{e14/frozen-cifar100-10t-keep/uniform/adamw0.05/shared/probe}{95.0}
\pndef{e14/frozen-cifar100-10t-keep/uniform/adamw0.05/shared/probeend}{94.8}
\pndef{e14/frozen-cifar100-10t-keep/uniform/adamw0.05/shared/probeendsd}{0.1}
\pndef{e14/frozen-cifar100-10t-keep/uniform/adamw0.05/shared/probefinal}{94.8}
\pndef{e14/frozen-cifar100-10t-keep/uniform/adamw0.05/shared/probefinalsd}{0.1}
\pndef{e14/frozen-cifar100-10t-keep/uniform/adamw0.05/shared/probesd}{0.1}
\pndef{e14/frozen-cifar100-10t-keep/uniform/adamw0.05/shared/rec}{16.1}
\pndef{e14/frozen-cifar100-10t-keep/uniform/adamw0.05/shared/recsd}{1.4}
\pndef{e14/frozen-cifar100-10t-keep/uniform/adamw0.05/shared/restored}{95.2}
\pndef{e14/frozen-cifar100-10t-keep/uniform/adamw0.05/shared/restoredsd}{0.1}
\pndef{e14/frozen-cifar100-10t-keep/uniform/adamw0.05/shared/startnorm}{0.953}
\pndef{e14/frozen-cifar100-10t-keep/uniform/adamw0.05/shared/startnormsd}{0.000}
\pndef{e14/frozen-cifar100-10t-keep/uniform/adamw0.05/shared/til}{95.3}
\pndef{e14/frozen-cifar100-10t-keep/uniform/adamw0.05/shared/tilsd}{0.1}
\pndef{e14/frozen-cifar100-10t-keep/uniform/adamw0.05/shared/val}{95.4}
\pndef{e14/frozen-cifar100-10t-keep/uniform/adamw0.05/shared/valsd}{0.2}
\pndef{e14/frozen-cifar100-10t/er/adam0/shared/acc}{94.0}
\pndef{e14/frozen-cifar100-10t/er/adam0/shared/accsd}{0.2}
\pndef{e14/frozen-cifar100-10t/er/adam0/shared/cil}{57.2}
\pndef{e14/frozen-cifar100-10t/er/adam0/shared/cilsd}{1.3}
\pndef{e14/frozen-cifar100-10t/er/adam0/shared/end}{93.7}
\pndef{e14/frozen-cifar100-10t/er/adam0/shared/endsd}{0.2}
\pndef{e14/frozen-cifar100-10t/er/adam0/shared/erasure}{1.6}
\pndef{e14/frozen-cifar100-10t/er/adam0/shared/erasurepair/ci}{[$+$1.4, $+$1.8]}
\pndef{e14/frozen-cifar100-10t/er/adam0/shared/erasurepair/diff}{$+$1.6}
\pndef{e14/frozen-cifar100-10t/er/adam0/shared/erasurepair/hw}{0.2}
\pndef{e14/frozen-cifar100-10t/er/adam0/shared/erasurepair/n}{10}
\pndef{e14/frozen-cifar100-10t/er/adam0/shared/erasurepair/p}{$<$0.001}
\pndef{e14/frozen-cifar100-10t/er/adam0/shared/erasurepair/wins}{10/10}
\pndef{e14/frozen-cifar100-10t/er/adam0/shared/erasuresd}{0.3}
\pndef{e14/frozen-cifar100-10t/er/adam0/shared/floss}{0.0}
\pndef{e14/frozen-cifar100-10t/er/adam0/shared/flosssd}{0.0}
\pndef{e14/frozen-cifar100-10t/er/adam0/shared/misfit}{-0.5}
\pndef{e14/frozen-cifar100-10t/er/adam0/shared/misfitsd}{0.2}
\pndef{e14/frozen-cifar100-10t/er/adam0/shared/n}{10}
\pndef{e14/frozen-cifar100-10t/er/adam0/shared/norm}{2.011}
\pndef{e14/frozen-cifar100-10t/er/adam0/shared/normsd}{0.008}
\pndef{e14/frozen-cifar100-10t/er/adam0/shared/probe}{95.0}
\pndef{e14/frozen-cifar100-10t/er/adam0/shared/probeend}{94.8}
\pndef{e14/frozen-cifar100-10t/er/adam0/shared/probeendsd}{0.1}
\pndef{e14/frozen-cifar100-10t/er/adam0/shared/probefinal}{94.8}
\pndef{e14/frozen-cifar100-10t/er/adam0/shared/probefinalsd}{0.1}
\pndef{e14/frozen-cifar100-10t/er/adam0/shared/probesd}{0.1}
\pndef{e14/frozen-cifar100-10t/er/adam0/shared/rec}{2.9}
\pndef{e14/frozen-cifar100-10t/er/adam0/shared/recsd}{0.4}
\pndef{e14/frozen-cifar100-10t/er/adam0/shared/restored}{95.3}
\pndef{e14/frozen-cifar100-10t/er/adam0/shared/restoredsd}{0.1}
\pndef{e14/frozen-cifar100-10t/er/adam0/shared/startnorm}{1.000}
\pndef{e14/frozen-cifar100-10t/er/adam0/shared/startnormsd}{0.000}
\pndef{e14/frozen-cifar100-10t/er/adam0/shared/til}{94.0}
\pndef{e14/frozen-cifar100-10t/er/adam0/shared/tilsd}{0.2}
\pndef{e14/frozen-cifar100-10t/er/adam0/shared/val}{94.3}
\pndef{e14/frozen-cifar100-10t/er/adam0/shared/valsd}{0.2}
\pndef{e14/frozen-cifar100-10t/er/adam0/shared_reinit/acc}{94.0}
\pndef{e14/frozen-cifar100-10t/er/adam0/shared_reinit/accsd}{0.2}
\pndef{e14/frozen-cifar100-10t/er/adam0/shared_reinit/cil}{57.2}
\pndef{e14/frozen-cifar100-10t/er/adam0/shared_reinit/cilsd}{1.2}
\pndef{e14/frozen-cifar100-10t/er/adam0/shared_reinit/end}{93.7}
\pndef{e14/frozen-cifar100-10t/er/adam0/shared_reinit/endsd}{0.3}
\pndef{e14/frozen-cifar100-10t/er/adam0/shared_reinit/erasure}{1.6}
\pndef{e14/frozen-cifar100-10t/er/adam0/shared_reinit/erasurepair/ci}{[$+$1.4, $+$1.8]}
\pndef{e14/frozen-cifar100-10t/er/adam0/shared_reinit/erasurepair/diff}{$+$1.6}
\pndef{e14/frozen-cifar100-10t/er/adam0/shared_reinit/erasurepair/hw}{0.2}
\pndef{e14/frozen-cifar100-10t/er/adam0/shared_reinit/erasurepair/n}{10}
\pndef{e14/frozen-cifar100-10t/er/adam0/shared_reinit/erasurepair/p}{$<$0.001}
\pndef{e14/frozen-cifar100-10t/er/adam0/shared_reinit/erasurepair/wins}{10/10}
\pndef{e14/frozen-cifar100-10t/er/adam0/shared_reinit/erasuresd}{0.3}
\pndef{e14/frozen-cifar100-10t/er/adam0/shared_reinit/floss}{0.0}
\pndef{e14/frozen-cifar100-10t/er/adam0/shared_reinit/flosssd}{0.0}
\pndef{e14/frozen-cifar100-10t/er/adam0/shared_reinit/misfit}{-0.6}
\pndef{e14/frozen-cifar100-10t/er/adam0/shared_reinit/misfitsd}{0.2}
\pndef{e14/frozen-cifar100-10t/er/adam0/shared_reinit/n}{10}
\pndef{e14/frozen-cifar100-10t/er/adam0/shared_reinit/norm}{2.013}
\pndef{e14/frozen-cifar100-10t/er/adam0/shared_reinit/normsd}{0.008}
\pndef{e14/frozen-cifar100-10t/er/adam0/shared_reinit/probe}{95.0}
\pndef{e14/frozen-cifar100-10t/er/adam0/shared_reinit/probeend}{94.8}
\pndef{e14/frozen-cifar100-10t/er/adam0/shared_reinit/probeendsd}{0.1}
\pndef{e14/frozen-cifar100-10t/er/adam0/shared_reinit/probefinal}{94.8}
\pndef{e14/frozen-cifar100-10t/er/adam0/shared_reinit/probefinalsd}{0.1}
\pndef{e14/frozen-cifar100-10t/er/adam0/shared_reinit/probesd}{0.1}
\pndef{e14/frozen-cifar100-10t/er/adam0/shared_reinit/rec}{2.9}
\pndef{e14/frozen-cifar100-10t/er/adam0/shared_reinit/recsd}{0.5}
\pndef{e14/frozen-cifar100-10t/er/adam0/shared_reinit/restored}{95.3}
\pndef{e14/frozen-cifar100-10t/er/adam0/shared_reinit/restoredsd}{0.1}
\pndef{e14/frozen-cifar100-10t/er/adam0/shared_reinit/startnorm}{1.000}
\pndef{e14/frozen-cifar100-10t/er/adam0/shared_reinit/startnormsd}{0.000}
\pndef{e14/frozen-cifar100-10t/er/adam0/shared_reinit/til}{94.0}
\pndef{e14/frozen-cifar100-10t/er/adam0/shared_reinit/tilsd}{0.2}
\pndef{e14/frozen-cifar100-10t/er/adam0/shared_reinit/val}{94.3}
\pndef{e14/frozen-cifar100-10t/er/adam0/shared_reinit/valsd}{0.2}
\pndef{e14/frozen-cifar100-10t/er/adaml21e-3/shared/acc}{93.5}
\pndef{e14/frozen-cifar100-10t/er/adaml21e-3/shared/accsd}{0.3}
\pndef{e14/frozen-cifar100-10t/er/adaml21e-3/shared/cil}{62.9}
\pndef{e14/frozen-cifar100-10t/er/adaml21e-3/shared/cilsd}{0.5}
\pndef{e14/frozen-cifar100-10t/er/adaml21e-3/shared/end}{93.2}
\pndef{e14/frozen-cifar100-10t/er/adaml21e-3/shared/endsd}{0.3}
\pndef{e14/frozen-cifar100-10t/er/adaml21e-3/shared/erasure}{2.4}
\pndef{e14/frozen-cifar100-10t/er/adaml21e-3/shared/erasurepair/ci}{[$+$2.2, $+$2.7]}
\pndef{e14/frozen-cifar100-10t/er/adaml21e-3/shared/erasurepair/diff}{$+$2.4}
\pndef{e14/frozen-cifar100-10t/er/adaml21e-3/shared/erasurepair/hw}{0.2}
\pndef{e14/frozen-cifar100-10t/er/adaml21e-3/shared/erasurepair/n}{10}
\pndef{e14/frozen-cifar100-10t/er/adaml21e-3/shared/erasurepair/p}{$<$0.001}
\pndef{e14/frozen-cifar100-10t/er/adaml21e-3/shared/erasurepair/wins}{10/10}
\pndef{e14/frozen-cifar100-10t/er/adaml21e-3/shared/erasuresd}{0.3}
\pndef{e14/frozen-cifar100-10t/er/adaml21e-3/shared/floss}{0.0}
\pndef{e14/frozen-cifar100-10t/er/adaml21e-3/shared/flosssd}{0.0}
\pndef{e14/frozen-cifar100-10t/er/adaml21e-3/shared/misfit}{-0.8}
\pndef{e14/frozen-cifar100-10t/er/adaml21e-3/shared/misfitsd}{0.1}
\pndef{e14/frozen-cifar100-10t/er/adaml21e-3/shared/n}{10}
\pndef{e14/frozen-cifar100-10t/er/adaml21e-3/shared/norm}{1.066}
\pndef{e14/frozen-cifar100-10t/er/adaml21e-3/shared/normsd}{0.010}
\pndef{e14/frozen-cifar100-10t/er/adaml21e-3/shared/probe}{95.0}
\pndef{e14/frozen-cifar100-10t/er/adaml21e-3/shared/probeend}{94.8}
\pndef{e14/frozen-cifar100-10t/er/adaml21e-3/shared/probeendsd}{0.1}
\pndef{e14/frozen-cifar100-10t/er/adaml21e-3/shared/probefinal}{94.8}
\pndef{e14/frozen-cifar100-10t/er/adaml21e-3/shared/probefinalsd}{0.1}
\pndef{e14/frozen-cifar100-10t/er/adaml21e-3/shared/probesd}{0.1}
\pndef{e14/frozen-cifar100-10t/er/adaml21e-3/shared/rec}{19.8}
\pndef{e14/frozen-cifar100-10t/er/adaml21e-3/shared/recsd}{0.7}
\pndef{e14/frozen-cifar100-10t/er/adaml21e-3/shared/restored}{95.6}
\pndef{e14/frozen-cifar100-10t/er/adaml21e-3/shared/restoredsd}{0.0}
\pndef{e14/frozen-cifar100-10t/er/adaml21e-3/shared/startnorm}{0.000}
\pndef{e14/frozen-cifar100-10t/er/adaml21e-3/shared/startnormsd}{0.000}
\pndef{e14/frozen-cifar100-10t/er/adaml21e-3/shared/til}{93.5}
\pndef{e14/frozen-cifar100-10t/er/adaml21e-3/shared/tilsd}{0.3}
\pndef{e14/frozen-cifar100-10t/er/adaml21e-3/shared/val}{93.8}
\pndef{e14/frozen-cifar100-10t/er/adaml21e-3/shared/valsd}{0.2}
\pndef{e14/frozen-cifar100-10t/er/adaml21e-4/shared/acc}{93.8}
\pndef{e14/frozen-cifar100-10t/er/adaml21e-4/shared/accsd}{0.3}
\pndef{e14/frozen-cifar100-10t/er/adaml21e-4/shared/cil}{65.3}
\pndef{e14/frozen-cifar100-10t/er/adaml21e-4/shared/cilsd}{0.4}
\pndef{e14/frozen-cifar100-10t/er/adaml21e-4/shared/end}{93.5}
\pndef{e14/frozen-cifar100-10t/er/adaml21e-4/shared/endsd}{0.4}
\pndef{e14/frozen-cifar100-10t/er/adaml21e-4/shared/erasure}{2.1}
\pndef{e14/frozen-cifar100-10t/er/adaml21e-4/shared/erasurepair/ci}{[$+$1.9, $+$2.4]}
\pndef{e14/frozen-cifar100-10t/er/adaml21e-4/shared/erasurepair/diff}{$+$2.1}
\pndef{e14/frozen-cifar100-10t/er/adaml21e-4/shared/erasurepair/hw}{0.3}
\pndef{e14/frozen-cifar100-10t/er/adaml21e-4/shared/erasurepair/n}{10}
\pndef{e14/frozen-cifar100-10t/er/adaml21e-4/shared/erasurepair/p}{$<$0.001}
\pndef{e14/frozen-cifar100-10t/er/adaml21e-4/shared/erasurepair/wins}{10/10}
\pndef{e14/frozen-cifar100-10t/er/adaml21e-4/shared/erasuresd}{0.4}
\pndef{e14/frozen-cifar100-10t/er/adaml21e-4/shared/floss}{0.0}
\pndef{e14/frozen-cifar100-10t/er/adaml21e-4/shared/flosssd}{0.0}
\pndef{e14/frozen-cifar100-10t/er/adaml21e-4/shared/misfit}{-0.8}
\pndef{e14/frozen-cifar100-10t/er/adaml21e-4/shared/misfitsd}{0.1}
\pndef{e14/frozen-cifar100-10t/er/adaml21e-4/shared/n}{10}
\pndef{e14/frozen-cifar100-10t/er/adaml21e-4/shared/norm}{1.371}
\pndef{e14/frozen-cifar100-10t/er/adaml21e-4/shared/normsd}{0.013}
\pndef{e14/frozen-cifar100-10t/er/adaml21e-4/shared/probe}{95.0}
\pndef{e14/frozen-cifar100-10t/er/adaml21e-4/shared/probeend}{94.8}
\pndef{e14/frozen-cifar100-10t/er/adaml21e-4/shared/probeendsd}{0.1}
\pndef{e14/frozen-cifar100-10t/er/adaml21e-4/shared/probefinal}{94.8}
\pndef{e14/frozen-cifar100-10t/er/adaml21e-4/shared/probefinalsd}{0.1}
\pndef{e14/frozen-cifar100-10t/er/adaml21e-4/shared/probesd}{0.1}
\pndef{e14/frozen-cifar100-10t/er/adaml21e-4/shared/rec}{12.1}
\pndef{e14/frozen-cifar100-10t/er/adaml21e-4/shared/recsd}{0.7}
\pndef{e14/frozen-cifar100-10t/er/adaml21e-4/shared/restored}{95.6}
\pndef{e14/frozen-cifar100-10t/er/adaml21e-4/shared/restoredsd}{0.0}
\pndef{e14/frozen-cifar100-10t/er/adaml21e-4/shared/startnorm}{0.000}
\pndef{e14/frozen-cifar100-10t/er/adaml21e-4/shared/startnormsd}{0.000}
\pndef{e14/frozen-cifar100-10t/er/adaml21e-4/shared/til}{93.8}
\pndef{e14/frozen-cifar100-10t/er/adaml21e-4/shared/tilsd}{0.3}
\pndef{e14/frozen-cifar100-10t/er/adaml21e-4/shared/val}{94.1}
\pndef{e14/frozen-cifar100-10t/er/adaml21e-4/shared/valsd}{0.2}
\pndef{e14/frozen-cifar100-10t/er/adaml21e-4/shared_reinit/acc}{93.7}
\pndef{e14/frozen-cifar100-10t/er/adaml21e-4/shared_reinit/accsd}{0.3}
\pndef{e14/frozen-cifar100-10t/er/adaml21e-4/shared_reinit/cil}{64.5}
\pndef{e14/frozen-cifar100-10t/er/adaml21e-4/shared_reinit/cilsd}{0.4}
\pndef{e14/frozen-cifar100-10t/er/adaml21e-4/shared_reinit/end}{93.4}
\pndef{e14/frozen-cifar100-10t/er/adaml21e-4/shared_reinit/endsd}{0.3}
\pndef{e14/frozen-cifar100-10t/er/adaml21e-4/shared_reinit/erasure}{1.9}
\pndef{e14/frozen-cifar100-10t/er/adaml21e-4/shared_reinit/erasurepair/ci}{[$+$1.7, $+$2.2]}
\pndef{e14/frozen-cifar100-10t/er/adaml21e-4/shared_reinit/erasurepair/diff}{$+$1.9}
\pndef{e14/frozen-cifar100-10t/er/adaml21e-4/shared_reinit/erasurepair/hw}{0.2}
\pndef{e14/frozen-cifar100-10t/er/adaml21e-4/shared_reinit/erasurepair/n}{10}
\pndef{e14/frozen-cifar100-10t/er/adaml21e-4/shared_reinit/erasurepair/p}{$<$0.001}
\pndef{e14/frozen-cifar100-10t/er/adaml21e-4/shared_reinit/erasurepair/wins}{10/10}
\pndef{e14/frozen-cifar100-10t/er/adaml21e-4/shared_reinit/erasuresd}{0.3}
\pndef{e14/frozen-cifar100-10t/er/adaml21e-4/shared_reinit/floss}{0.0}
\pndef{e14/frozen-cifar100-10t/er/adaml21e-4/shared_reinit/flosssd}{0.0}
\pndef{e14/frozen-cifar100-10t/er/adaml21e-4/shared_reinit/misfit}{-0.6}
\pndef{e14/frozen-cifar100-10t/er/adaml21e-4/shared_reinit/misfitsd}{0.2}
\pndef{e14/frozen-cifar100-10t/er/adaml21e-4/shared_reinit/n}{10}
\pndef{e14/frozen-cifar100-10t/er/adaml21e-4/shared_reinit/norm}{1.208}
\pndef{e14/frozen-cifar100-10t/er/adaml21e-4/shared_reinit/normsd}{0.012}
\pndef{e14/frozen-cifar100-10t/er/adaml21e-4/shared_reinit/probe}{95.0}
\pndef{e14/frozen-cifar100-10t/er/adaml21e-4/shared_reinit/probeend}{94.8}
\pndef{e14/frozen-cifar100-10t/er/adaml21e-4/shared_reinit/probeendsd}{0.1}
\pndef{e14/frozen-cifar100-10t/er/adaml21e-4/shared_reinit/probefinal}{94.8}
\pndef{e14/frozen-cifar100-10t/er/adaml21e-4/shared_reinit/probefinalsd}{0.1}
\pndef{e14/frozen-cifar100-10t/er/adaml21e-4/shared_reinit/probesd}{0.1}
\pndef{e14/frozen-cifar100-10t/er/adaml21e-4/shared_reinit/rec}{11.9}
\pndef{e14/frozen-cifar100-10t/er/adaml21e-4/shared_reinit/recsd}{1.3}
\pndef{e14/frozen-cifar100-10t/er/adaml21e-4/shared_reinit/restored}{95.3}
\pndef{e14/frozen-cifar100-10t/er/adaml21e-4/shared_reinit/restoredsd}{0.1}
\pndef{e14/frozen-cifar100-10t/er/adaml21e-4/shared_reinit/startnorm}{0.000}
\pndef{e14/frozen-cifar100-10t/er/adaml21e-4/shared_reinit/startnormsd}{0.000}
\pndef{e14/frozen-cifar100-10t/er/adaml21e-4/shared_reinit/til}{93.7}
\pndef{e14/frozen-cifar100-10t/er/adaml21e-4/shared_reinit/tilsd}{0.3}
\pndef{e14/frozen-cifar100-10t/er/adaml21e-4/shared_reinit/val}{94.0}
\pndef{e14/frozen-cifar100-10t/er/adaml21e-4/shared_reinit/valsd}{0.2}
\pndef{e14/frozen-cifar100-10t/er/adaml21e-5/shared/acc}{94.0}
\pndef{e14/frozen-cifar100-10t/er/adaml21e-5/shared/accsd}{0.3}
\pndef{e14/frozen-cifar100-10t/er/adaml21e-5/shared/cil}{64.6}
\pndef{e14/frozen-cifar100-10t/er/adaml21e-5/shared/cilsd}{0.8}
\pndef{e14/frozen-cifar100-10t/er/adaml21e-5/shared/end}{93.7}
\pndef{e14/frozen-cifar100-10t/er/adaml21e-5/shared/endsd}{0.3}
\pndef{e14/frozen-cifar100-10t/er/adaml21e-5/shared/erasure}{1.9}
\pndef{e14/frozen-cifar100-10t/er/adaml21e-5/shared/erasurepair/ci}{[$+$1.7, $+$2.2]}
\pndef{e14/frozen-cifar100-10t/er/adaml21e-5/shared/erasurepair/diff}{$+$1.9}
\pndef{e14/frozen-cifar100-10t/er/adaml21e-5/shared/erasurepair/hw}{0.2}
\pndef{e14/frozen-cifar100-10t/er/adaml21e-5/shared/erasurepair/n}{10}
\pndef{e14/frozen-cifar100-10t/er/adaml21e-5/shared/erasurepair/p}{$<$0.001}
\pndef{e14/frozen-cifar100-10t/er/adaml21e-5/shared/erasurepair/wins}{10/10}
\pndef{e14/frozen-cifar100-10t/er/adaml21e-5/shared/erasuresd}{0.3}
\pndef{e14/frozen-cifar100-10t/er/adaml21e-5/shared/floss}{0.0}
\pndef{e14/frozen-cifar100-10t/er/adaml21e-5/shared/flosssd}{0.0}
\pndef{e14/frozen-cifar100-10t/er/adaml21e-5/shared/misfit}{-0.8}
\pndef{e14/frozen-cifar100-10t/er/adaml21e-5/shared/misfitsd}{0.1}
\pndef{e14/frozen-cifar100-10t/er/adaml21e-5/shared/n}{10}
\pndef{e14/frozen-cifar100-10t/er/adaml21e-5/shared/norm}{1.643}
\pndef{e14/frozen-cifar100-10t/er/adaml21e-5/shared/normsd}{0.013}
\pndef{e14/frozen-cifar100-10t/er/adaml21e-5/shared/probe}{95.0}
\pndef{e14/frozen-cifar100-10t/er/adaml21e-5/shared/probeend}{94.8}
\pndef{e14/frozen-cifar100-10t/er/adaml21e-5/shared/probeendsd}{0.1}
\pndef{e14/frozen-cifar100-10t/er/adaml21e-5/shared/probefinal}{94.8}
\pndef{e14/frozen-cifar100-10t/er/adaml21e-5/shared/probefinalsd}{0.1}
\pndef{e14/frozen-cifar100-10t/er/adaml21e-5/shared/probesd}{0.1}
\pndef{e14/frozen-cifar100-10t/er/adaml21e-5/shared/rec}{7.6}
\pndef{e14/frozen-cifar100-10t/er/adaml21e-5/shared/recsd}{1.0}
\pndef{e14/frozen-cifar100-10t/er/adaml21e-5/shared/restored}{95.6}
\pndef{e14/frozen-cifar100-10t/er/adaml21e-5/shared/restoredsd}{0.0}
\pndef{e14/frozen-cifar100-10t/er/adaml21e-5/shared/startnorm}{0.000}
\pndef{e14/frozen-cifar100-10t/er/adaml21e-5/shared/startnormsd}{0.000}
\pndef{e14/frozen-cifar100-10t/er/adaml21e-5/shared/til}{94.0}
\pndef{e14/frozen-cifar100-10t/er/adaml21e-5/shared/tilsd}{0.3}
\pndef{e14/frozen-cifar100-10t/er/adaml21e-5/shared/val}{94.2}
\pndef{e14/frozen-cifar100-10t/er/adaml21e-5/shared/valsd}{0.2}
\pndef{e14/frozen-cifar100-10t/er/adamw0.01/shared/acc}{94.0}
\pndef{e14/frozen-cifar100-10t/er/adamw0.01/shared/accsd}{0.2}
\pndef{e14/frozen-cifar100-10t/er/adamw0.01/shared/cil}{57.2}
\pndef{e14/frozen-cifar100-10t/er/adamw0.01/shared/cilsd}{1.3}
\pndef{e14/frozen-cifar100-10t/er/adamw0.01/shared/end}{93.7}
\pndef{e14/frozen-cifar100-10t/er/adamw0.01/shared/endsd}{0.2}
\pndef{e14/frozen-cifar100-10t/er/adamw0.01/shared/erasure}{1.6}
\pndef{e14/frozen-cifar100-10t/er/adamw0.01/shared/erasurepair/ci}{[$+$1.4, $+$1.8]}
\pndef{e14/frozen-cifar100-10t/er/adamw0.01/shared/erasurepair/diff}{$+$1.6}
\pndef{e14/frozen-cifar100-10t/er/adamw0.01/shared/erasurepair/hw}{0.2}
\pndef{e14/frozen-cifar100-10t/er/adamw0.01/shared/erasurepair/n}{10}
\pndef{e14/frozen-cifar100-10t/er/adamw0.01/shared/erasurepair/p}{$<$0.001}
\pndef{e14/frozen-cifar100-10t/er/adamw0.01/shared/erasurepair/wins}{10/10}
\pndef{e14/frozen-cifar100-10t/er/adamw0.01/shared/erasuresd}{0.3}
\pndef{e14/frozen-cifar100-10t/er/adamw0.01/shared/floss}{0.0}
\pndef{e14/frozen-cifar100-10t/er/adamw0.01/shared/flosssd}{0.0}
\pndef{e14/frozen-cifar100-10t/er/adamw0.01/shared/misfit}{-0.5}
\pndef{e14/frozen-cifar100-10t/er/adamw0.01/shared/misfitsd}{0.2}
\pndef{e14/frozen-cifar100-10t/er/adamw0.01/shared/n}{10}
\pndef{e14/frozen-cifar100-10t/er/adamw0.01/shared/norm}{2.006}
\pndef{e14/frozen-cifar100-10t/er/adamw0.01/shared/normsd}{0.008}
\pndef{e14/frozen-cifar100-10t/er/adamw0.01/shared/probe}{95.0}
\pndef{e14/frozen-cifar100-10t/er/adamw0.01/shared/probeend}{94.8}
\pndef{e14/frozen-cifar100-10t/er/adamw0.01/shared/probeendsd}{0.1}
\pndef{e14/frozen-cifar100-10t/er/adamw0.01/shared/probefinal}{94.8}
\pndef{e14/frozen-cifar100-10t/er/adamw0.01/shared/probefinalsd}{0.1}
\pndef{e14/frozen-cifar100-10t/er/adamw0.01/shared/probesd}{0.1}
\pndef{e14/frozen-cifar100-10t/er/adamw0.01/shared/rec}{2.9}
\pndef{e14/frozen-cifar100-10t/er/adamw0.01/shared/recsd}{0.4}
\pndef{e14/frozen-cifar100-10t/er/adamw0.01/shared/restored}{95.3}
\pndef{e14/frozen-cifar100-10t/er/adamw0.01/shared/restoredsd}{0.1}
\pndef{e14/frozen-cifar100-10t/er/adamw0.01/shared/startnorm}{0.990}
\pndef{e14/frozen-cifar100-10t/er/adamw0.01/shared/startnormsd}{0.000}
\pndef{e14/frozen-cifar100-10t/er/adamw0.01/shared/til}{94.0}
\pndef{e14/frozen-cifar100-10t/er/adamw0.01/shared/tilsd}{0.2}
\pndef{e14/frozen-cifar100-10t/er/adamw0.01/shared/val}{94.3}
\pndef{e14/frozen-cifar100-10t/er/adamw0.01/shared/valsd}{0.2}
\pndef{e14/frozen-cifar100-10t/er/adamw0.05/shared/acc}{94.0}
\pndef{e14/frozen-cifar100-10t/er/adamw0.05/shared/accsd}{0.2}
\pndef{e14/frozen-cifar100-10t/er/adamw0.05/shared/cil}{57.3}
\pndef{e14/frozen-cifar100-10t/er/adamw0.05/shared/cilsd}{1.3}
\pndef{e14/frozen-cifar100-10t/er/adamw0.05/shared/end}{93.7}
\pndef{e14/frozen-cifar100-10t/er/adamw0.05/shared/endsd}{0.3}
\pndef{e14/frozen-cifar100-10t/er/adamw0.05/shared/erasure}{1.7}
\pndef{e14/frozen-cifar100-10t/er/adamw0.05/shared/erasurepair/ci}{[$+$1.5, $+$1.8]}
\pndef{e14/frozen-cifar100-10t/er/adamw0.05/shared/erasurepair/diff}{$+$1.7}
\pndef{e14/frozen-cifar100-10t/er/adamw0.05/shared/erasurepair/hw}{0.2}
\pndef{e14/frozen-cifar100-10t/er/adamw0.05/shared/erasurepair/n}{10}
\pndef{e14/frozen-cifar100-10t/er/adamw0.05/shared/erasurepair/p}{$<$0.001}
\pndef{e14/frozen-cifar100-10t/er/adamw0.05/shared/erasurepair/wins}{10/10}
\pndef{e14/frozen-cifar100-10t/er/adamw0.05/shared/erasuresd}{0.3}
\pndef{e14/frozen-cifar100-10t/er/adamw0.05/shared/floss}{0.0}
\pndef{e14/frozen-cifar100-10t/er/adamw0.05/shared/flosssd}{0.0}
\pndef{e14/frozen-cifar100-10t/er/adamw0.05/shared/misfit}{-0.5}
\pndef{e14/frozen-cifar100-10t/er/adamw0.05/shared/misfitsd}{0.2}
\pndef{e14/frozen-cifar100-10t/er/adamw0.05/shared/n}{10}
\pndef{e14/frozen-cifar100-10t/er/adamw0.05/shared/norm}{1.984}
\pndef{e14/frozen-cifar100-10t/er/adamw0.05/shared/normsd}{0.007}
\pndef{e14/frozen-cifar100-10t/er/adamw0.05/shared/probe}{95.0}
\pndef{e14/frozen-cifar100-10t/er/adamw0.05/shared/probeend}{94.8}
\pndef{e14/frozen-cifar100-10t/er/adamw0.05/shared/probeendsd}{0.1}
\pndef{e14/frozen-cifar100-10t/er/adamw0.05/shared/probefinal}{94.8}
\pndef{e14/frozen-cifar100-10t/er/adamw0.05/shared/probefinalsd}{0.1}
\pndef{e14/frozen-cifar100-10t/er/adamw0.05/shared/probesd}{0.1}
\pndef{e14/frozen-cifar100-10t/er/adamw0.05/shared/rec}{3.1}
\pndef{e14/frozen-cifar100-10t/er/adamw0.05/shared/recsd}{0.5}
\pndef{e14/frozen-cifar100-10t/er/adamw0.05/shared/restored}{95.3}
\pndef{e14/frozen-cifar100-10t/er/adamw0.05/shared/restoredsd}{0.1}
\pndef{e14/frozen-cifar100-10t/er/adamw0.05/shared/startnorm}{0.953}
\pndef{e14/frozen-cifar100-10t/er/adamw0.05/shared/startnormsd}{0.000}
\pndef{e14/frozen-cifar100-10t/er/adamw0.05/shared/til}{94.0}
\pndef{e14/frozen-cifar100-10t/er/adamw0.05/shared/tilsd}{0.2}
\pndef{e14/frozen-cifar100-10t/er/adamw0.05/shared/val}{94.3}
\pndef{e14/frozen-cifar100-10t/er/adamw0.05/shared/valsd}{0.2}
\pndef{e14/frozen-cifar100-10t/er/adamw0.05/shared_reinit/acc}{94.0}
\pndef{e14/frozen-cifar100-10t/er/adamw0.05/shared_reinit/accsd}{0.2}
\pndef{e14/frozen-cifar100-10t/er/adamw0.05/shared_reinit/cil}{57.4}
\pndef{e14/frozen-cifar100-10t/er/adamw0.05/shared_reinit/cilsd}{1.1}
\pndef{e14/frozen-cifar100-10t/er/adamw0.05/shared_reinit/end}{93.7}
\pndef{e14/frozen-cifar100-10t/er/adamw0.05/shared_reinit/endsd}{0.3}
\pndef{e14/frozen-cifar100-10t/er/adamw0.05/shared_reinit/erasure}{1.7}
\pndef{e14/frozen-cifar100-10t/er/adamw0.05/shared_reinit/erasurepair/ci}{[$+$1.5, $+$1.8]}
\pndef{e14/frozen-cifar100-10t/er/adamw0.05/shared_reinit/erasurepair/diff}{$+$1.7}
\pndef{e14/frozen-cifar100-10t/er/adamw0.05/shared_reinit/erasurepair/hw}{0.2}
\pndef{e14/frozen-cifar100-10t/er/adamw0.05/shared_reinit/erasurepair/n}{10}
\pndef{e14/frozen-cifar100-10t/er/adamw0.05/shared_reinit/erasurepair/p}{$<$0.001}
\pndef{e14/frozen-cifar100-10t/er/adamw0.05/shared_reinit/erasurepair/wins}{10/10}
\pndef{e14/frozen-cifar100-10t/er/adamw0.05/shared_reinit/erasuresd}{0.3}
\pndef{e14/frozen-cifar100-10t/er/adamw0.05/shared_reinit/floss}{0.0}
\pndef{e14/frozen-cifar100-10t/er/adamw0.05/shared_reinit/flosssd}{0.0}
\pndef{e14/frozen-cifar100-10t/er/adamw0.05/shared_reinit/misfit}{-0.6}
\pndef{e14/frozen-cifar100-10t/er/adamw0.05/shared_reinit/misfitsd}{0.2}
\pndef{e14/frozen-cifar100-10t/er/adamw0.05/shared_reinit/n}{10}
\pndef{e14/frozen-cifar100-10t/er/adamw0.05/shared_reinit/norm}{1.973}
\pndef{e14/frozen-cifar100-10t/er/adamw0.05/shared_reinit/normsd}{0.008}
\pndef{e14/frozen-cifar100-10t/er/adamw0.05/shared_reinit/probe}{95.0}
\pndef{e14/frozen-cifar100-10t/er/adamw0.05/shared_reinit/probeend}{94.8}
\pndef{e14/frozen-cifar100-10t/er/adamw0.05/shared_reinit/probeendsd}{0.1}
\pndef{e14/frozen-cifar100-10t/er/adamw0.05/shared_reinit/probefinal}{94.8}
\pndef{e14/frozen-cifar100-10t/er/adamw0.05/shared_reinit/probefinalsd}{0.1}
\pndef{e14/frozen-cifar100-10t/er/adamw0.05/shared_reinit/probesd}{0.1}
\pndef{e14/frozen-cifar100-10t/er/adamw0.05/shared_reinit/rec}{3.1}
\pndef{e14/frozen-cifar100-10t/er/adamw0.05/shared_reinit/recsd}{0.5}
\pndef{e14/frozen-cifar100-10t/er/adamw0.05/shared_reinit/restored}{95.4}
\pndef{e14/frozen-cifar100-10t/er/adamw0.05/shared_reinit/restoredsd}{0.1}
\pndef{e14/frozen-cifar100-10t/er/adamw0.05/shared_reinit/startnorm}{0.953}
\pndef{e14/frozen-cifar100-10t/er/adamw0.05/shared_reinit/startnormsd}{0.000}
\pndef{e14/frozen-cifar100-10t/er/adamw0.05/shared_reinit/til}{94.0}
\pndef{e14/frozen-cifar100-10t/er/adamw0.05/shared_reinit/tilsd}{0.2}
\pndef{e14/frozen-cifar100-10t/er/adamw0.05/shared_reinit/val}{94.2}
\pndef{e14/frozen-cifar100-10t/er/adamw0.05/shared_reinit/valsd}{0.2}
\pndef{e14/frozen-cifar100-10t/er/adamw0.1/shared/acc}{94.0}
\pndef{e14/frozen-cifar100-10t/er/adamw0.1/shared/accsd}{0.2}
\pndef{e14/frozen-cifar100-10t/er/adamw0.1/shared/cil}{57.4}
\pndef{e14/frozen-cifar100-10t/er/adamw0.1/shared/cilsd}{1.2}
\pndef{e14/frozen-cifar100-10t/er/adamw0.1/shared/end}{93.7}
\pndef{e14/frozen-cifar100-10t/er/adamw0.1/shared/endsd}{0.3}
\pndef{e14/frozen-cifar100-10t/er/adamw0.1/shared/erasure}{1.7}
\pndef{e14/frozen-cifar100-10t/er/adamw0.1/shared/erasurepair/ci}{[$+$1.5, $+$1.9]}
\pndef{e14/frozen-cifar100-10t/er/adamw0.1/shared/erasurepair/diff}{$+$1.7}
\pndef{e14/frozen-cifar100-10t/er/adamw0.1/shared/erasurepair/hw}{0.2}
\pndef{e14/frozen-cifar100-10t/er/adamw0.1/shared/erasurepair/n}{10}
\pndef{e14/frozen-cifar100-10t/er/adamw0.1/shared/erasurepair/p}{$<$0.001}
\pndef{e14/frozen-cifar100-10t/er/adamw0.1/shared/erasurepair/wins}{10/10}
\pndef{e14/frozen-cifar100-10t/er/adamw0.1/shared/erasuresd}{0.3}
\pndef{e14/frozen-cifar100-10t/er/adamw0.1/shared/floss}{0.0}
\pndef{e14/frozen-cifar100-10t/er/adamw0.1/shared/flosssd}{0.0}
\pndef{e14/frozen-cifar100-10t/er/adamw0.1/shared/misfit}{-0.6}
\pndef{e14/frozen-cifar100-10t/er/adamw0.1/shared/misfitsd}{0.2}
\pndef{e14/frozen-cifar100-10t/er/adamw0.1/shared/n}{10}
\pndef{e14/frozen-cifar100-10t/er/adamw0.1/shared/norm}{1.959}
\pndef{e14/frozen-cifar100-10t/er/adamw0.1/shared/normsd}{0.007}
\pndef{e14/frozen-cifar100-10t/er/adamw0.1/shared/probe}{95.0}
\pndef{e14/frozen-cifar100-10t/er/adamw0.1/shared/probeend}{94.8}
\pndef{e14/frozen-cifar100-10t/er/adamw0.1/shared/probeendsd}{0.1}
\pndef{e14/frozen-cifar100-10t/er/adamw0.1/shared/probefinal}{94.8}
\pndef{e14/frozen-cifar100-10t/er/adamw0.1/shared/probefinalsd}{0.1}
\pndef{e14/frozen-cifar100-10t/er/adamw0.1/shared/probesd}{0.1}
\pndef{e14/frozen-cifar100-10t/er/adamw0.1/shared/rec}{3.3}
\pndef{e14/frozen-cifar100-10t/er/adamw0.1/shared/recsd}{0.5}
\pndef{e14/frozen-cifar100-10t/er/adamw0.1/shared/restored}{95.3}
\pndef{e14/frozen-cifar100-10t/er/adamw0.1/shared/restoredsd}{0.1}
\pndef{e14/frozen-cifar100-10t/er/adamw0.1/shared/startnorm}{0.909}
\pndef{e14/frozen-cifar100-10t/er/adamw0.1/shared/startnormsd}{0.000}
\pndef{e14/frozen-cifar100-10t/er/adamw0.1/shared/til}{94.0}
\pndef{e14/frozen-cifar100-10t/er/adamw0.1/shared/tilsd}{0.2}
\pndef{e14/frozen-cifar100-10t/er/adamw0.1/shared/val}{94.2}
\pndef{e14/frozen-cifar100-10t/er/adamw0.1/shared/valsd}{0.2}
\pndef{e14/frozen-cifar100-10t/er/sgd1e-4/shared/acc}{94.5}
\pndef{e14/frozen-cifar100-10t/er/sgd1e-4/shared/accsd}{0.2}
\pndef{e14/frozen-cifar100-10t/er/sgd1e-4/shared/cil}{65.4}
\pndef{e14/frozen-cifar100-10t/er/sgd1e-4/shared/cilsd}{2.1}
\pndef{e14/frozen-cifar100-10t/er/sgd1e-4/shared/end}{94.3}
\pndef{e14/frozen-cifar100-10t/er/sgd1e-4/shared/endsd}{0.3}
\pndef{e14/frozen-cifar100-10t/er/sgd1e-4/shared/erasure}{0.7}
\pndef{e14/frozen-cifar100-10t/er/sgd1e-4/shared/erasurepair/ci}{[$+$0.5, $+$0.8]}
\pndef{e14/frozen-cifar100-10t/er/sgd1e-4/shared/erasurepair/diff}{$+$0.7}
\pndef{e14/frozen-cifar100-10t/er/sgd1e-4/shared/erasurepair/hw}{0.2}
\pndef{e14/frozen-cifar100-10t/er/sgd1e-4/shared/erasurepair/n}{10}
\pndef{e14/frozen-cifar100-10t/er/sgd1e-4/shared/erasurepair/p}{$<$0.001}
\pndef{e14/frozen-cifar100-10t/er/sgd1e-4/shared/erasurepair/wins}{10/10}
\pndef{e14/frozen-cifar100-10t/er/sgd1e-4/shared/erasuresd}{0.2}
\pndef{e14/frozen-cifar100-10t/er/sgd1e-4/shared/floss}{0.0}
\pndef{e14/frozen-cifar100-10t/er/sgd1e-4/shared/flosssd}{0.0}
\pndef{e14/frozen-cifar100-10t/er/sgd1e-4/shared/misfit}{-0.3}
\pndef{e14/frozen-cifar100-10t/er/sgd1e-4/shared/misfitsd}{0.1}
\pndef{e14/frozen-cifar100-10t/er/sgd1e-4/shared/n}{10}
\pndef{e14/frozen-cifar100-10t/er/sgd1e-4/shared/norm}{1.070}
\pndef{e14/frozen-cifar100-10t/er/sgd1e-4/shared/normsd}{0.016}
\pndef{e14/frozen-cifar100-10t/er/sgd1e-4/shared/probe}{95.0}
\pndef{e14/frozen-cifar100-10t/er/sgd1e-4/shared/probeend}{94.8}
\pndef{e14/frozen-cifar100-10t/er/sgd1e-4/shared/probeendsd}{0.1}
\pndef{e14/frozen-cifar100-10t/er/sgd1e-4/shared/probefinal}{94.8}
\pndef{e14/frozen-cifar100-10t/er/sgd1e-4/shared/probefinalsd}{0.1}
\pndef{e14/frozen-cifar100-10t/er/sgd1e-4/shared/probesd}{0.1}
\pndef{e14/frozen-cifar100-10t/er/sgd1e-4/shared/rec}{10.0}
\pndef{e14/frozen-cifar100-10t/er/sgd1e-4/shared/recsd}{2.8}
\pndef{e14/frozen-cifar100-10t/er/sgd1e-4/shared/restored}{95.0}
\pndef{e14/frozen-cifar100-10t/er/sgd1e-4/shared/restoredsd}{0.1}
\pndef{e14/frozen-cifar100-10t/er/sgd1e-4/shared/startnorm}{0.955}
\pndef{e14/frozen-cifar100-10t/er/sgd1e-4/shared/startnormsd}{0.000}
\pndef{e14/frozen-cifar100-10t/er/sgd1e-4/shared/til}{94.5}
\pndef{e14/frozen-cifar100-10t/er/sgd1e-4/shared/tilsd}{0.2}
\pndef{e14/frozen-cifar100-10t/er/sgd1e-4/shared/val}{94.8}
\pndef{e14/frozen-cifar100-10t/er/sgd1e-4/shared/valsd}{0.4}
\pndef{e14/frozen-cifar100-10t/uniform/adam0/shared/acc}{95.4}
\pndef{e14/frozen-cifar100-10t/uniform/adam0/shared/accsd}{0.1}
\pndef{e14/frozen-cifar100-10t/uniform/adam0/shared/cil}{72.7}
\pndef{e14/frozen-cifar100-10t/uniform/adam0/shared/cilsd}{0.4}
\pndef{e14/frozen-cifar100-10t/uniform/adam0/shared/end}{95.3}
\pndef{e14/frozen-cifar100-10t/uniform/adam0/shared/endsd}{0.1}
\pndef{e14/frozen-cifar100-10t/uniform/adam0/shared/erasure}{0.0}
\pndef{e14/frozen-cifar100-10t/uniform/adam0/shared/erasurepair/ci}{[0.0, 0.0]}
\pndef{e14/frozen-cifar100-10t/uniform/adam0/shared/erasurepair/diff}{0.0}
\pndef{e14/frozen-cifar100-10t/uniform/adam0/shared/erasurepair/hw}{0.0}
\pndef{e14/frozen-cifar100-10t/uniform/adam0/shared/erasurepair/n}{10}
\pndef{e14/frozen-cifar100-10t/uniform/adam0/shared/erasurepair/p}{--}
\pndef{e14/frozen-cifar100-10t/uniform/adam0/shared/erasurepair/wins}{0/10}
\pndef{e14/frozen-cifar100-10t/uniform/adam0/shared/erasuresd}{0.0}
\pndef{e14/frozen-cifar100-10t/uniform/adam0/shared/floss}{0.0}
\pndef{e14/frozen-cifar100-10t/uniform/adam0/shared/flosssd}{0.0}
\pndef{e14/frozen-cifar100-10t/uniform/adam0/shared/misfit}{-0.5}
\pndef{e14/frozen-cifar100-10t/uniform/adam0/shared/misfitsd}{0.2}
\pndef{e14/frozen-cifar100-10t/uniform/adam0/shared/n}{10}
\pndef{e14/frozen-cifar100-10t/uniform/adam0/shared/norm}{1.000}
\pndef{e14/frozen-cifar100-10t/uniform/adam0/shared/normsd}{0.000}
\pndef{e14/frozen-cifar100-10t/uniform/adam0/shared/probe}{95.0}
\pndef{e14/frozen-cifar100-10t/uniform/adam0/shared/probeend}{94.8}
\pndef{e14/frozen-cifar100-10t/uniform/adam0/shared/probeendsd}{0.1}
\pndef{e14/frozen-cifar100-10t/uniform/adam0/shared/probefinal}{94.8}
\pndef{e14/frozen-cifar100-10t/uniform/adam0/shared/probefinalsd}{0.1}
\pndef{e14/frozen-cifar100-10t/uniform/adam0/shared/probesd}{0.1}
\pndef{e14/frozen-cifar100-10t/uniform/adam0/shared/rec}{11.2}
\pndef{e14/frozen-cifar100-10t/uniform/adam0/shared/recsd}{0.6}
\pndef{e14/frozen-cifar100-10t/uniform/adam0/shared/restored}{95.3}
\pndef{e14/frozen-cifar100-10t/uniform/adam0/shared/restoredsd}{0.1}
\pndef{e14/frozen-cifar100-10t/uniform/adam0/shared/startnorm}{1.000}
\pndef{e14/frozen-cifar100-10t/uniform/adam0/shared/startnormsd}{0.000}
\pndef{e14/frozen-cifar100-10t/uniform/adam0/shared/til}{95.4}
\pndef{e14/frozen-cifar100-10t/uniform/adam0/shared/tilsd}{0.1}
\pndef{e14/frozen-cifar100-10t/uniform/adam0/shared/val}{95.6}
\pndef{e14/frozen-cifar100-10t/uniform/adam0/shared/valsd}{0.1}
\pndef{e14/frozen-cifar100-10t/uniform/adam0/shared_reinit/acc}{95.5}
\pndef{e14/frozen-cifar100-10t/uniform/adam0/shared_reinit/accsd}{0.1}
\pndef{e14/frozen-cifar100-10t/uniform/adam0/shared_reinit/cil}{73.2}
\pndef{e14/frozen-cifar100-10t/uniform/adam0/shared_reinit/cilsd}{0.3}
\pndef{e14/frozen-cifar100-10t/uniform/adam0/shared_reinit/end}{95.3}
\pndef{e14/frozen-cifar100-10t/uniform/adam0/shared_reinit/endsd}{0.1}
\pndef{e14/frozen-cifar100-10t/uniform/adam0/shared_reinit/erasure}{0.0}
\pndef{e14/frozen-cifar100-10t/uniform/adam0/shared_reinit/erasurepair/ci}{[0.0, 0.0]}
\pndef{e14/frozen-cifar100-10t/uniform/adam0/shared_reinit/erasurepair/diff}{0.0}
\pndef{e14/frozen-cifar100-10t/uniform/adam0/shared_reinit/erasurepair/hw}{0.0}
\pndef{e14/frozen-cifar100-10t/uniform/adam0/shared_reinit/erasurepair/n}{10}
\pndef{e14/frozen-cifar100-10t/uniform/adam0/shared_reinit/erasurepair/p}{--}
\pndef{e14/frozen-cifar100-10t/uniform/adam0/shared_reinit/erasurepair/wins}{0/10}
\pndef{e14/frozen-cifar100-10t/uniform/adam0/shared_reinit/erasuresd}{0.0}
\pndef{e14/frozen-cifar100-10t/uniform/adam0/shared_reinit/floss}{0.0}
\pndef{e14/frozen-cifar100-10t/uniform/adam0/shared_reinit/flosssd}{0.0}
\pndef{e14/frozen-cifar100-10t/uniform/adam0/shared_reinit/misfit}{-0.6}
\pndef{e14/frozen-cifar100-10t/uniform/adam0/shared_reinit/misfitsd}{0.2}
\pndef{e14/frozen-cifar100-10t/uniform/adam0/shared_reinit/n}{10}
\pndef{e14/frozen-cifar100-10t/uniform/adam0/shared_reinit/norm}{1.000}
\pndef{e14/frozen-cifar100-10t/uniform/adam0/shared_reinit/normsd}{0.000}
\pndef{e14/frozen-cifar100-10t/uniform/adam0/shared_reinit/probe}{95.0}
\pndef{e14/frozen-cifar100-10t/uniform/adam0/shared_reinit/probeend}{94.8}
\pndef{e14/frozen-cifar100-10t/uniform/adam0/shared_reinit/probeendsd}{0.1}
\pndef{e14/frozen-cifar100-10t/uniform/adam0/shared_reinit/probefinal}{94.8}
\pndef{e14/frozen-cifar100-10t/uniform/adam0/shared_reinit/probefinalsd}{0.1}
\pndef{e14/frozen-cifar100-10t/uniform/adam0/shared_reinit/probesd}{0.1}
\pndef{e14/frozen-cifar100-10t/uniform/adam0/shared_reinit/rec}{11.9}
\pndef{e14/frozen-cifar100-10t/uniform/adam0/shared_reinit/recsd}{0.7}
\pndef{e14/frozen-cifar100-10t/uniform/adam0/shared_reinit/restored}{95.3}
\pndef{e14/frozen-cifar100-10t/uniform/adam0/shared_reinit/restoredsd}{0.1}
\pndef{e14/frozen-cifar100-10t/uniform/adam0/shared_reinit/startnorm}{1.000}
\pndef{e14/frozen-cifar100-10t/uniform/adam0/shared_reinit/startnormsd}{0.000}
\pndef{e14/frozen-cifar100-10t/uniform/adam0/shared_reinit/til}{95.5}
\pndef{e14/frozen-cifar100-10t/uniform/adam0/shared_reinit/tilsd}{0.1}
\pndef{e14/frozen-cifar100-10t/uniform/adam0/shared_reinit/val}{95.5}
\pndef{e14/frozen-cifar100-10t/uniform/adam0/shared_reinit/valsd}{0.1}
\pndef{e14/frozen-cifar100-10t/uniform/adaml21e-3/shared/acc}{20.9}
\pndef{e14/frozen-cifar100-10t/uniform/adaml21e-3/shared/accsd}{1.3}
\pndef{e14/frozen-cifar100-10t/uniform/adaml21e-3/shared/cil}{9.7}
\pndef{e14/frozen-cifar100-10t/uniform/adaml21e-3/shared/cilsd}{0.0}
\pndef{e14/frozen-cifar100-10t/uniform/adaml21e-3/shared/end}{12.4}
\pndef{e14/frozen-cifar100-10t/uniform/adaml21e-3/shared/endsd}{1.4}
\pndef{e14/frozen-cifar100-10t/uniform/adaml21e-3/shared/erasure}{83.2}
\pndef{e14/frozen-cifar100-10t/uniform/adaml21e-3/shared/erasurepair/ci}{[$+$82.2, $+$84.1]}
\pndef{e14/frozen-cifar100-10t/uniform/adaml21e-3/shared/erasurepair/diff}{$+$83.2}
\pndef{e14/frozen-cifar100-10t/uniform/adaml21e-3/shared/erasurepair/hw}{1.0}
\pndef{e14/frozen-cifar100-10t/uniform/adaml21e-3/shared/erasurepair/n}{10}
\pndef{e14/frozen-cifar100-10t/uniform/adaml21e-3/shared/erasurepair/p}{$<$0.001}
\pndef{e14/frozen-cifar100-10t/uniform/adaml21e-3/shared/erasurepair/wins}{10/10}
\pndef{e14/frozen-cifar100-10t/uniform/adaml21e-3/shared/erasuresd}{1.4}
\pndef{e14/frozen-cifar100-10t/uniform/adaml21e-3/shared/floss}{0.0}
\pndef{e14/frozen-cifar100-10t/uniform/adaml21e-3/shared/flosssd}{0.0}
\pndef{e14/frozen-cifar100-10t/uniform/adaml21e-3/shared/misfit}{-0.8}
\pndef{e14/frozen-cifar100-10t/uniform/adaml21e-3/shared/misfitsd}{0.1}
\pndef{e14/frozen-cifar100-10t/uniform/adaml21e-3/shared/n}{10}
\pndef{e14/frozen-cifar100-10t/uniform/adaml21e-3/shared/norm}{0.000}
\pndef{e14/frozen-cifar100-10t/uniform/adaml21e-3/shared/normsd}{0.000}
\pndef{e14/frozen-cifar100-10t/uniform/adaml21e-3/shared/probe}{95.0}
\pndef{e14/frozen-cifar100-10t/uniform/adaml21e-3/shared/probeend}{94.8}
\pndef{e14/frozen-cifar100-10t/uniform/adaml21e-3/shared/probeendsd}{0.1}
\pndef{e14/frozen-cifar100-10t/uniform/adaml21e-3/shared/probefinal}{94.8}
\pndef{e14/frozen-cifar100-10t/uniform/adaml21e-3/shared/probefinalsd}{0.1}
\pndef{e14/frozen-cifar100-10t/uniform/adaml21e-3/shared/probesd}{0.1}
\pndef{e14/frozen-cifar100-10t/uniform/adaml21e-3/shared/rec}{100.0}
\pndef{e14/frozen-cifar100-10t/uniform/adaml21e-3/shared/recsd}{0.0}
\pndef{e14/frozen-cifar100-10t/uniform/adaml21e-3/shared/restored}{95.6}
\pndef{e14/frozen-cifar100-10t/uniform/adaml21e-3/shared/restoredsd}{0.0}
\pndef{e14/frozen-cifar100-10t/uniform/adaml21e-3/shared/startnorm}{0.000}
\pndef{e14/frozen-cifar100-10t/uniform/adaml21e-3/shared/startnormsd}{0.000}
\pndef{e14/frozen-cifar100-10t/uniform/adaml21e-3/shared/til}{20.9}
\pndef{e14/frozen-cifar100-10t/uniform/adaml21e-3/shared/tilsd}{1.3}
\pndef{e14/frozen-cifar100-10t/uniform/adaml21e-3/shared/val}{20.9}
\pndef{e14/frozen-cifar100-10t/uniform/adaml21e-3/shared/valsd}{1.0}
\pndef{e14/frozen-cifar100-10t/uniform/adaml21e-4/shared/acc}{17.0}
\pndef{e14/frozen-cifar100-10t/uniform/adaml21e-4/shared/accsd}{0.7}
\pndef{e14/frozen-cifar100-10t/uniform/adaml21e-4/shared/cil}{9.7}
\pndef{e14/frozen-cifar100-10t/uniform/adaml21e-4/shared/cilsd}{0.0}
\pndef{e14/frozen-cifar100-10t/uniform/adaml21e-4/shared/end}{8.1}
\pndef{e14/frozen-cifar100-10t/uniform/adaml21e-4/shared/endsd}{0.7}
\pndef{e14/frozen-cifar100-10t/uniform/adaml21e-4/shared/erasure}{87.5}
\pndef{e14/frozen-cifar100-10t/uniform/adaml21e-4/shared/erasurepair/ci}{[$+$87.0, $+$88.0]}
\pndef{e14/frozen-cifar100-10t/uniform/adaml21e-4/shared/erasurepair/diff}{$+$87.5}
\pndef{e14/frozen-cifar100-10t/uniform/adaml21e-4/shared/erasurepair/hw}{0.5}
\pndef{e14/frozen-cifar100-10t/uniform/adaml21e-4/shared/erasurepair/n}{10}
\pndef{e14/frozen-cifar100-10t/uniform/adaml21e-4/shared/erasurepair/p}{$<$0.001}
\pndef{e14/frozen-cifar100-10t/uniform/adaml21e-4/shared/erasurepair/wins}{10/10}
\pndef{e14/frozen-cifar100-10t/uniform/adaml21e-4/shared/erasuresd}{0.7}
\pndef{e14/frozen-cifar100-10t/uniform/adaml21e-4/shared/floss}{0.0}
\pndef{e14/frozen-cifar100-10t/uniform/adaml21e-4/shared/flosssd}{0.0}
\pndef{e14/frozen-cifar100-10t/uniform/adaml21e-4/shared/misfit}{-0.8}
\pndef{e14/frozen-cifar100-10t/uniform/adaml21e-4/shared/misfitsd}{0.1}
\pndef{e14/frozen-cifar100-10t/uniform/adaml21e-4/shared/n}{10}
\pndef{e14/frozen-cifar100-10t/uniform/adaml21e-4/shared/norm}{0.000}
\pndef{e14/frozen-cifar100-10t/uniform/adaml21e-4/shared/normsd}{0.000}
\pndef{e14/frozen-cifar100-10t/uniform/adaml21e-4/shared/probe}{95.0}
\pndef{e14/frozen-cifar100-10t/uniform/adaml21e-4/shared/probeend}{94.8}
\pndef{e14/frozen-cifar100-10t/uniform/adaml21e-4/shared/probeendsd}{0.1}
\pndef{e14/frozen-cifar100-10t/uniform/adaml21e-4/shared/probefinal}{94.8}
\pndef{e14/frozen-cifar100-10t/uniform/adaml21e-4/shared/probefinalsd}{0.1}
\pndef{e14/frozen-cifar100-10t/uniform/adaml21e-4/shared/probesd}{0.1}
\pndef{e14/frozen-cifar100-10t/uniform/adaml21e-4/shared/rec}{100.0}
\pndef{e14/frozen-cifar100-10t/uniform/adaml21e-4/shared/recsd}{0.0}
\pndef{e14/frozen-cifar100-10t/uniform/adaml21e-4/shared/restored}{95.6}
\pndef{e14/frozen-cifar100-10t/uniform/adaml21e-4/shared/restoredsd}{0.0}
\pndef{e14/frozen-cifar100-10t/uniform/adaml21e-4/shared/startnorm}{0.000}
\pndef{e14/frozen-cifar100-10t/uniform/adaml21e-4/shared/startnormsd}{0.000}
\pndef{e14/frozen-cifar100-10t/uniform/adaml21e-4/shared/til}{17.0}
\pndef{e14/frozen-cifar100-10t/uniform/adaml21e-4/shared/tilsd}{0.7}
\pndef{e14/frozen-cifar100-10t/uniform/adaml21e-4/shared/val}{17.2}
\pndef{e14/frozen-cifar100-10t/uniform/adaml21e-4/shared/valsd}{0.6}
\pndef{e14/frozen-cifar100-10t/uniform/adaml21e-4/shared_reinit/acc}{19.1}
\pndef{e14/frozen-cifar100-10t/uniform/adaml21e-4/shared_reinit/accsd}{1.3}
\pndef{e14/frozen-cifar100-10t/uniform/adaml21e-4/shared_reinit/cil}{9.7}
\pndef{e14/frozen-cifar100-10t/uniform/adaml21e-4/shared_reinit/cilsd}{0.0}
\pndef{e14/frozen-cifar100-10t/uniform/adaml21e-4/shared_reinit/end}{10.5}
\pndef{e14/frozen-cifar100-10t/uniform/adaml21e-4/shared_reinit/endsd}{1.4}
\pndef{e14/frozen-cifar100-10t/uniform/adaml21e-4/shared_reinit/erasure}{84.9}
\pndef{e14/frozen-cifar100-10t/uniform/adaml21e-4/shared_reinit/erasurepair/ci}{[$+$83.8, $+$85.9]}
\pndef{e14/frozen-cifar100-10t/uniform/adaml21e-4/shared_reinit/erasurepair/diff}{$+$84.9}
\pndef{e14/frozen-cifar100-10t/uniform/adaml21e-4/shared_reinit/erasurepair/hw}{1.0}
\pndef{e14/frozen-cifar100-10t/uniform/adaml21e-4/shared_reinit/erasurepair/n}{10}
\pndef{e14/frozen-cifar100-10t/uniform/adaml21e-4/shared_reinit/erasurepair/p}{$<$0.001}
\pndef{e14/frozen-cifar100-10t/uniform/adaml21e-4/shared_reinit/erasurepair/wins}{10/10}
\pndef{e14/frozen-cifar100-10t/uniform/adaml21e-4/shared_reinit/erasuresd}{1.4}
\pndef{e14/frozen-cifar100-10t/uniform/adaml21e-4/shared_reinit/floss}{0.0}
\pndef{e14/frozen-cifar100-10t/uniform/adaml21e-4/shared_reinit/flosssd}{0.0}
\pndef{e14/frozen-cifar100-10t/uniform/adaml21e-4/shared_reinit/misfit}{-0.6}
\pndef{e14/frozen-cifar100-10t/uniform/adaml21e-4/shared_reinit/misfitsd}{0.2}
\pndef{e14/frozen-cifar100-10t/uniform/adaml21e-4/shared_reinit/n}{10}
\pndef{e14/frozen-cifar100-10t/uniform/adaml21e-4/shared_reinit/norm}{0.000}
\pndef{e14/frozen-cifar100-10t/uniform/adaml21e-4/shared_reinit/normsd}{0.000}
\pndef{e14/frozen-cifar100-10t/uniform/adaml21e-4/shared_reinit/probe}{95.0}
\pndef{e14/frozen-cifar100-10t/uniform/adaml21e-4/shared_reinit/probeend}{94.8}
\pndef{e14/frozen-cifar100-10t/uniform/adaml21e-4/shared_reinit/probeendsd}{0.1}
\pndef{e14/frozen-cifar100-10t/uniform/adaml21e-4/shared_reinit/probefinal}{94.8}
\pndef{e14/frozen-cifar100-10t/uniform/adaml21e-4/shared_reinit/probefinalsd}{0.1}
\pndef{e14/frozen-cifar100-10t/uniform/adaml21e-4/shared_reinit/probesd}{0.1}
\pndef{e14/frozen-cifar100-10t/uniform/adaml21e-4/shared_reinit/rec}{100.0}
\pndef{e14/frozen-cifar100-10t/uniform/adaml21e-4/shared_reinit/recsd}{0.0}
\pndef{e14/frozen-cifar100-10t/uniform/adaml21e-4/shared_reinit/restored}{95.3}
\pndef{e14/frozen-cifar100-10t/uniform/adaml21e-4/shared_reinit/restoredsd}{0.1}
\pndef{e14/frozen-cifar100-10t/uniform/adaml21e-4/shared_reinit/startnorm}{0.000}
\pndef{e14/frozen-cifar100-10t/uniform/adaml21e-4/shared_reinit/startnormsd}{0.000}
\pndef{e14/frozen-cifar100-10t/uniform/adaml21e-4/shared_reinit/til}{19.1}
\pndef{e14/frozen-cifar100-10t/uniform/adaml21e-4/shared_reinit/tilsd}{1.3}
\pndef{e14/frozen-cifar100-10t/uniform/adaml21e-4/shared_reinit/val}{19.1}
\pndef{e14/frozen-cifar100-10t/uniform/adaml21e-4/shared_reinit/valsd}{1.2}
\pndef{e14/frozen-cifar100-10t/uniform/adaml21e-5/shared/acc}{15.0}
\pndef{e14/frozen-cifar100-10t/uniform/adaml21e-5/shared/accsd}{0.4}
\pndef{e14/frozen-cifar100-10t/uniform/adaml21e-5/shared/cil}{9.7}
\pndef{e14/frozen-cifar100-10t/uniform/adaml21e-5/shared/cilsd}{0.0}
\pndef{e14/frozen-cifar100-10t/uniform/adaml21e-5/shared/end}{5.9}
\pndef{e14/frozen-cifar100-10t/uniform/adaml21e-5/shared/endsd}{0.5}
\pndef{e14/frozen-cifar100-10t/uniform/adaml21e-5/shared/erasure}{89.7}
\pndef{e14/frozen-cifar100-10t/uniform/adaml21e-5/shared/erasurepair/ci}{[$+$89.4, $+$90.1]}
\pndef{e14/frozen-cifar100-10t/uniform/adaml21e-5/shared/erasurepair/diff}{$+$89.7}
\pndef{e14/frozen-cifar100-10t/uniform/adaml21e-5/shared/erasurepair/hw}{0.3}
\pndef{e14/frozen-cifar100-10t/uniform/adaml21e-5/shared/erasurepair/n}{10}
\pndef{e14/frozen-cifar100-10t/uniform/adaml21e-5/shared/erasurepair/p}{$<$0.001}
\pndef{e14/frozen-cifar100-10t/uniform/adaml21e-5/shared/erasurepair/wins}{10/10}
\pndef{e14/frozen-cifar100-10t/uniform/adaml21e-5/shared/erasuresd}{0.5}
\pndef{e14/frozen-cifar100-10t/uniform/adaml21e-5/shared/floss}{0.0}
\pndef{e14/frozen-cifar100-10t/uniform/adaml21e-5/shared/flosssd}{0.0}
\pndef{e14/frozen-cifar100-10t/uniform/adaml21e-5/shared/misfit}{-0.8}
\pndef{e14/frozen-cifar100-10t/uniform/adaml21e-5/shared/misfitsd}{0.1}
\pndef{e14/frozen-cifar100-10t/uniform/adaml21e-5/shared/n}{10}
\pndef{e14/frozen-cifar100-10t/uniform/adaml21e-5/shared/norm}{0.000}
\pndef{e14/frozen-cifar100-10t/uniform/adaml21e-5/shared/normsd}{0.000}
\pndef{e14/frozen-cifar100-10t/uniform/adaml21e-5/shared/probe}{95.0}
\pndef{e14/frozen-cifar100-10t/uniform/adaml21e-5/shared/probeend}{94.8}
\pndef{e14/frozen-cifar100-10t/uniform/adaml21e-5/shared/probeendsd}{0.1}
\pndef{e14/frozen-cifar100-10t/uniform/adaml21e-5/shared/probefinal}{94.8}
\pndef{e14/frozen-cifar100-10t/uniform/adaml21e-5/shared/probefinalsd}{0.1}
\pndef{e14/frozen-cifar100-10t/uniform/adaml21e-5/shared/probesd}{0.1}
\pndef{e14/frozen-cifar100-10t/uniform/adaml21e-5/shared/rec}{100.0}
\pndef{e14/frozen-cifar100-10t/uniform/adaml21e-5/shared/recsd}{0.0}
\pndef{e14/frozen-cifar100-10t/uniform/adaml21e-5/shared/restored}{95.6}
\pndef{e14/frozen-cifar100-10t/uniform/adaml21e-5/shared/restoredsd}{0.0}
\pndef{e14/frozen-cifar100-10t/uniform/adaml21e-5/shared/startnorm}{0.000}
\pndef{e14/frozen-cifar100-10t/uniform/adaml21e-5/shared/startnormsd}{0.000}
\pndef{e14/frozen-cifar100-10t/uniform/adaml21e-5/shared/til}{15.0}
\pndef{e14/frozen-cifar100-10t/uniform/adaml21e-5/shared/tilsd}{0.4}
\pndef{e14/frozen-cifar100-10t/uniform/adaml21e-5/shared/val}{15.0}
\pndef{e14/frozen-cifar100-10t/uniform/adaml21e-5/shared/valsd}{0.5}
\pndef{e14/frozen-cifar100-10t/uniform/adamw0.01/shared/acc}{95.4}
\pndef{e14/frozen-cifar100-10t/uniform/adamw0.01/shared/accsd}{0.1}
\pndef{e14/frozen-cifar100-10t/uniform/adamw0.01/shared/cil}{72.7}
\pndef{e14/frozen-cifar100-10t/uniform/adamw0.01/shared/cilsd}{0.5}
\pndef{e14/frozen-cifar100-10t/uniform/adamw0.01/shared/end}{95.3}
\pndef{e14/frozen-cifar100-10t/uniform/adamw0.01/shared/endsd}{0.1}
\pndef{e14/frozen-cifar100-10t/uniform/adamw0.01/shared/erasure}{0.0}
\pndef{e14/frozen-cifar100-10t/uniform/adamw0.01/shared/erasurepair/ci}{[0.0, 0.0]}
\pndef{e14/frozen-cifar100-10t/uniform/adamw0.01/shared/erasurepair/diff}{0.0}
\pndef{e14/frozen-cifar100-10t/uniform/adamw0.01/shared/erasurepair/hw}{0.0}
\pndef{e14/frozen-cifar100-10t/uniform/adamw0.01/shared/erasurepair/n}{10}
\pndef{e14/frozen-cifar100-10t/uniform/adamw0.01/shared/erasurepair/p}{--}
\pndef{e14/frozen-cifar100-10t/uniform/adamw0.01/shared/erasurepair/wins}{0/10}
\pndef{e14/frozen-cifar100-10t/uniform/adamw0.01/shared/erasuresd}{0.0}
\pndef{e14/frozen-cifar100-10t/uniform/adamw0.01/shared/floss}{0.0}
\pndef{e14/frozen-cifar100-10t/uniform/adamw0.01/shared/flosssd}{0.0}
\pndef{e14/frozen-cifar100-10t/uniform/adamw0.01/shared/misfit}{-0.5}
\pndef{e14/frozen-cifar100-10t/uniform/adamw0.01/shared/misfitsd}{0.2}
\pndef{e14/frozen-cifar100-10t/uniform/adamw0.01/shared/n}{10}
\pndef{e14/frozen-cifar100-10t/uniform/adamw0.01/shared/norm}{0.990}
\pndef{e14/frozen-cifar100-10t/uniform/adamw0.01/shared/normsd}{0.000}
\pndef{e14/frozen-cifar100-10t/uniform/adamw0.01/shared/probe}{95.0}
\pndef{e14/frozen-cifar100-10t/uniform/adamw0.01/shared/probeend}{94.8}
\pndef{e14/frozen-cifar100-10t/uniform/adamw0.01/shared/probeendsd}{0.1}
\pndef{e14/frozen-cifar100-10t/uniform/adamw0.01/shared/probefinal}{94.8}
\pndef{e14/frozen-cifar100-10t/uniform/adamw0.01/shared/probefinalsd}{0.1}
\pndef{e14/frozen-cifar100-10t/uniform/adamw0.01/shared/probesd}{0.1}
\pndef{e14/frozen-cifar100-10t/uniform/adamw0.01/shared/rec}{11.5}
\pndef{e14/frozen-cifar100-10t/uniform/adamw0.01/shared/recsd}{0.6}
\pndef{e14/frozen-cifar100-10t/uniform/adamw0.01/shared/restored}{95.3}
\pndef{e14/frozen-cifar100-10t/uniform/adamw0.01/shared/restoredsd}{0.1}
\pndef{e14/frozen-cifar100-10t/uniform/adamw0.01/shared/startnorm}{0.990}
\pndef{e14/frozen-cifar100-10t/uniform/adamw0.01/shared/startnormsd}{0.000}
\pndef{e14/frozen-cifar100-10t/uniform/adamw0.01/shared/til}{95.4}
\pndef{e14/frozen-cifar100-10t/uniform/adamw0.01/shared/tilsd}{0.1}
\pndef{e14/frozen-cifar100-10t/uniform/adamw0.01/shared/val}{95.6}
\pndef{e14/frozen-cifar100-10t/uniform/adamw0.01/shared/valsd}{0.1}
\pndef{e14/frozen-cifar100-10t/uniform/adamw0.05/shared/acc}{95.5}
\pndef{e14/frozen-cifar100-10t/uniform/adamw0.05/shared/accsd}{0.1}
\pndef{e14/frozen-cifar100-10t/uniform/adamw0.05/shared/cil}{72.5}
\pndef{e14/frozen-cifar100-10t/uniform/adamw0.05/shared/cilsd}{0.4}
\pndef{e14/frozen-cifar100-10t/uniform/adamw0.05/shared/end}{95.3}
\pndef{e14/frozen-cifar100-10t/uniform/adamw0.05/shared/endsd}{0.1}
\pndef{e14/frozen-cifar100-10t/uniform/adamw0.05/shared/erasure}{0.0}
\pndef{e14/frozen-cifar100-10t/uniform/adamw0.05/shared/erasurepair/ci}{[0.0, 0.0]}
\pndef{e14/frozen-cifar100-10t/uniform/adamw0.05/shared/erasurepair/diff}{0.0}
\pndef{e14/frozen-cifar100-10t/uniform/adamw0.05/shared/erasurepair/hw}{0.0}
\pndef{e14/frozen-cifar100-10t/uniform/adamw0.05/shared/erasurepair/n}{10}
\pndef{e14/frozen-cifar100-10t/uniform/adamw0.05/shared/erasurepair/p}{--}
\pndef{e14/frozen-cifar100-10t/uniform/adamw0.05/shared/erasurepair/wins}{0/10}
\pndef{e14/frozen-cifar100-10t/uniform/adamw0.05/shared/erasuresd}{0.0}
\pndef{e14/frozen-cifar100-10t/uniform/adamw0.05/shared/floss}{0.0}
\pndef{e14/frozen-cifar100-10t/uniform/adamw0.05/shared/flosssd}{0.0}
\pndef{e14/frozen-cifar100-10t/uniform/adamw0.05/shared/misfit}{-0.5}
\pndef{e14/frozen-cifar100-10t/uniform/adamw0.05/shared/misfitsd}{0.2}
\pndef{e14/frozen-cifar100-10t/uniform/adamw0.05/shared/n}{10}
\pndef{e14/frozen-cifar100-10t/uniform/adamw0.05/shared/norm}{0.953}
\pndef{e14/frozen-cifar100-10t/uniform/adamw0.05/shared/normsd}{0.000}
\pndef{e14/frozen-cifar100-10t/uniform/adamw0.05/shared/probe}{95.0}
\pndef{e14/frozen-cifar100-10t/uniform/adamw0.05/shared/probeend}{94.8}
\pndef{e14/frozen-cifar100-10t/uniform/adamw0.05/shared/probeendsd}{0.1}
\pndef{e14/frozen-cifar100-10t/uniform/adamw0.05/shared/probefinal}{94.8}
\pndef{e14/frozen-cifar100-10t/uniform/adamw0.05/shared/probefinalsd}{0.1}
\pndef{e14/frozen-cifar100-10t/uniform/adamw0.05/shared/probesd}{0.1}
\pndef{e14/frozen-cifar100-10t/uniform/adamw0.05/shared/rec}{12.6}
\pndef{e14/frozen-cifar100-10t/uniform/adamw0.05/shared/recsd}{0.6}
\pndef{e14/frozen-cifar100-10t/uniform/adamw0.05/shared/restored}{95.3}
\pndef{e14/frozen-cifar100-10t/uniform/adamw0.05/shared/restoredsd}{0.1}
\pndef{e14/frozen-cifar100-10t/uniform/adamw0.05/shared/startnorm}{0.953}
\pndef{e14/frozen-cifar100-10t/uniform/adamw0.05/shared/startnormsd}{0.000}
\pndef{e14/frozen-cifar100-10t/uniform/adamw0.05/shared/til}{95.5}
\pndef{e14/frozen-cifar100-10t/uniform/adamw0.05/shared/tilsd}{0.1}
\pndef{e14/frozen-cifar100-10t/uniform/adamw0.05/shared/val}{95.6}
\pndef{e14/frozen-cifar100-10t/uniform/adamw0.05/shared/valsd}{0.1}
\pndef{e14/frozen-cifar100-10t/uniform/adamw0.05/shared_reinit/acc}{95.5}
\pndef{e14/frozen-cifar100-10t/uniform/adamw0.05/shared_reinit/accsd}{0.1}
\pndef{e14/frozen-cifar100-10t/uniform/adamw0.05/shared_reinit/cil}{72.1}
\pndef{e14/frozen-cifar100-10t/uniform/adamw0.05/shared_reinit/cilsd}{0.4}
\pndef{e14/frozen-cifar100-10t/uniform/adamw0.05/shared_reinit/end}{95.4}
\pndef{e14/frozen-cifar100-10t/uniform/adamw0.05/shared_reinit/endsd}{0.1}
\pndef{e14/frozen-cifar100-10t/uniform/adamw0.05/shared_reinit/erasure}{0.0}
\pndef{e14/frozen-cifar100-10t/uniform/adamw0.05/shared_reinit/erasurepair/ci}{[0.0, 0.0]}
\pndef{e14/frozen-cifar100-10t/uniform/adamw0.05/shared_reinit/erasurepair/diff}{0.0}
\pndef{e14/frozen-cifar100-10t/uniform/adamw0.05/shared_reinit/erasurepair/hw}{0.0}
\pndef{e14/frozen-cifar100-10t/uniform/adamw0.05/shared_reinit/erasurepair/n}{10}
\pndef{e14/frozen-cifar100-10t/uniform/adamw0.05/shared_reinit/erasurepair/p}{--}
\pndef{e14/frozen-cifar100-10t/uniform/adamw0.05/shared_reinit/erasurepair/wins}{0/10}
\pndef{e14/frozen-cifar100-10t/uniform/adamw0.05/shared_reinit/erasuresd}{0.0}
\pndef{e14/frozen-cifar100-10t/uniform/adamw0.05/shared_reinit/floss}{0.0}
\pndef{e14/frozen-cifar100-10t/uniform/adamw0.05/shared_reinit/flosssd}{0.0}
\pndef{e14/frozen-cifar100-10t/uniform/adamw0.05/shared_reinit/misfit}{-0.6}
\pndef{e14/frozen-cifar100-10t/uniform/adamw0.05/shared_reinit/misfitsd}{0.2}
\pndef{e14/frozen-cifar100-10t/uniform/adamw0.05/shared_reinit/n}{10}
\pndef{e14/frozen-cifar100-10t/uniform/adamw0.05/shared_reinit/norm}{0.953}
\pndef{e14/frozen-cifar100-10t/uniform/adamw0.05/shared_reinit/normsd}{0.000}
\pndef{e14/frozen-cifar100-10t/uniform/adamw0.05/shared_reinit/probe}{95.0}
\pndef{e14/frozen-cifar100-10t/uniform/adamw0.05/shared_reinit/probeend}{94.8}
\pndef{e14/frozen-cifar100-10t/uniform/adamw0.05/shared_reinit/probeendsd}{0.1}
\pndef{e14/frozen-cifar100-10t/uniform/adamw0.05/shared_reinit/probefinal}{94.8}
\pndef{e14/frozen-cifar100-10t/uniform/adamw0.05/shared_reinit/probefinalsd}{0.1}
\pndef{e14/frozen-cifar100-10t/uniform/adamw0.05/shared_reinit/probesd}{0.1}
\pndef{e14/frozen-cifar100-10t/uniform/adamw0.05/shared_reinit/rec}{12.5}
\pndef{e14/frozen-cifar100-10t/uniform/adamw0.05/shared_reinit/recsd}{0.9}
\pndef{e14/frozen-cifar100-10t/uniform/adamw0.05/shared_reinit/restored}{95.4}
\pndef{e14/frozen-cifar100-10t/uniform/adamw0.05/shared_reinit/restoredsd}{0.1}
\pndef{e14/frozen-cifar100-10t/uniform/adamw0.05/shared_reinit/startnorm}{0.953}
\pndef{e14/frozen-cifar100-10t/uniform/adamw0.05/shared_reinit/startnormsd}{0.000}
\pndef{e14/frozen-cifar100-10t/uniform/adamw0.05/shared_reinit/til}{95.5}
\pndef{e14/frozen-cifar100-10t/uniform/adamw0.05/shared_reinit/tilsd}{0.1}
\pndef{e14/frozen-cifar100-10t/uniform/adamw0.05/shared_reinit/val}{95.6}
\pndef{e14/frozen-cifar100-10t/uniform/adamw0.05/shared_reinit/valsd}{0.1}
\pndef{e14/frozen-cifar100-10t/uniform/adamw0.1/shared/acc}{95.5}
\pndef{e14/frozen-cifar100-10t/uniform/adamw0.1/shared/accsd}{0.1}
\pndef{e14/frozen-cifar100-10t/uniform/adamw0.1/shared/cil}{71.8}
\pndef{e14/frozen-cifar100-10t/uniform/adamw0.1/shared/cilsd}{0.4}
\pndef{e14/frozen-cifar100-10t/uniform/adamw0.1/shared/end}{95.3}
\pndef{e14/frozen-cifar100-10t/uniform/adamw0.1/shared/endsd}{0.1}
\pndef{e14/frozen-cifar100-10t/uniform/adamw0.1/shared/erasure}{0.0}
\pndef{e14/frozen-cifar100-10t/uniform/adamw0.1/shared/erasurepair/ci}{[0.0, 0.0]}
\pndef{e14/frozen-cifar100-10t/uniform/adamw0.1/shared/erasurepair/diff}{0.0}
\pndef{e14/frozen-cifar100-10t/uniform/adamw0.1/shared/erasurepair/hw}{0.0}
\pndef{e14/frozen-cifar100-10t/uniform/adamw0.1/shared/erasurepair/n}{10}
\pndef{e14/frozen-cifar100-10t/uniform/adamw0.1/shared/erasurepair/p}{--}
\pndef{e14/frozen-cifar100-10t/uniform/adamw0.1/shared/erasurepair/wins}{0/10}
\pndef{e14/frozen-cifar100-10t/uniform/adamw0.1/shared/erasuresd}{0.0}
\pndef{e14/frozen-cifar100-10t/uniform/adamw0.1/shared/floss}{0.0}
\pndef{e14/frozen-cifar100-10t/uniform/adamw0.1/shared/flosssd}{0.0}
\pndef{e14/frozen-cifar100-10t/uniform/adamw0.1/shared/misfit}{-0.6}
\pndef{e14/frozen-cifar100-10t/uniform/adamw0.1/shared/misfitsd}{0.2}
\pndef{e14/frozen-cifar100-10t/uniform/adamw0.1/shared/n}{10}
\pndef{e14/frozen-cifar100-10t/uniform/adamw0.1/shared/norm}{0.909}
\pndef{e14/frozen-cifar100-10t/uniform/adamw0.1/shared/normsd}{0.000}
\pndef{e14/frozen-cifar100-10t/uniform/adamw0.1/shared/probe}{95.0}
\pndef{e14/frozen-cifar100-10t/uniform/adamw0.1/shared/probeend}{94.8}
\pndef{e14/frozen-cifar100-10t/uniform/adamw0.1/shared/probeendsd}{0.1}
\pndef{e14/frozen-cifar100-10t/uniform/adamw0.1/shared/probefinal}{94.8}
\pndef{e14/frozen-cifar100-10t/uniform/adamw0.1/shared/probefinalsd}{0.1}
\pndef{e14/frozen-cifar100-10t/uniform/adamw0.1/shared/probesd}{0.1}
\pndef{e14/frozen-cifar100-10t/uniform/adamw0.1/shared/rec}{14.2}
\pndef{e14/frozen-cifar100-10t/uniform/adamw0.1/shared/recsd}{0.6}
\pndef{e14/frozen-cifar100-10t/uniform/adamw0.1/shared/restored}{95.3}
\pndef{e14/frozen-cifar100-10t/uniform/adamw0.1/shared/restoredsd}{0.1}
\pndef{e14/frozen-cifar100-10t/uniform/adamw0.1/shared/startnorm}{0.909}
\pndef{e14/frozen-cifar100-10t/uniform/adamw0.1/shared/startnormsd}{0.000}
\pndef{e14/frozen-cifar100-10t/uniform/adamw0.1/shared/til}{95.5}
\pndef{e14/frozen-cifar100-10t/uniform/adamw0.1/shared/tilsd}{0.1}
\pndef{e14/frozen-cifar100-10t/uniform/adamw0.1/shared/val}{95.6}
\pndef{e14/frozen-cifar100-10t/uniform/adamw0.1/shared/valsd}{0.1}
\pndef{e14/frozen-cifar100-10t/uniform/sgd1e-4/shared/acc}{95.1}
\pndef{e14/frozen-cifar100-10t/uniform/sgd1e-4/shared/accsd}{0.1}
\pndef{e14/frozen-cifar100-10t/uniform/sgd1e-4/shared/cil}{69.1}
\pndef{e14/frozen-cifar100-10t/uniform/sgd1e-4/shared/cilsd}{1.7}
\pndef{e14/frozen-cifar100-10t/uniform/sgd1e-4/shared/end}{95.0}
\pndef{e14/frozen-cifar100-10t/uniform/sgd1e-4/shared/endsd}{0.1}
\pndef{e14/frozen-cifar100-10t/uniform/sgd1e-4/shared/erasure}{0.0}
\pndef{e14/frozen-cifar100-10t/uniform/sgd1e-4/shared/erasurepair/ci}{[0.0, 0.0]}
\pndef{e14/frozen-cifar100-10t/uniform/sgd1e-4/shared/erasurepair/diff}{0.0}
\pndef{e14/frozen-cifar100-10t/uniform/sgd1e-4/shared/erasurepair/hw}{0.0}
\pndef{e14/frozen-cifar100-10t/uniform/sgd1e-4/shared/erasurepair/n}{10}
\pndef{e14/frozen-cifar100-10t/uniform/sgd1e-4/shared/erasurepair/p}{--}
\pndef{e14/frozen-cifar100-10t/uniform/sgd1e-4/shared/erasurepair/wins}{0/10}
\pndef{e14/frozen-cifar100-10t/uniform/sgd1e-4/shared/erasuresd}{0.0}
\pndef{e14/frozen-cifar100-10t/uniform/sgd1e-4/shared/floss}{0.0}
\pndef{e14/frozen-cifar100-10t/uniform/sgd1e-4/shared/flosssd}{0.0}
\pndef{e14/frozen-cifar100-10t/uniform/sgd1e-4/shared/misfit}{-0.3}
\pndef{e14/frozen-cifar100-10t/uniform/sgd1e-4/shared/misfitsd}{0.1}
\pndef{e14/frozen-cifar100-10t/uniform/sgd1e-4/shared/n}{10}
\pndef{e14/frozen-cifar100-10t/uniform/sgd1e-4/shared/norm}{0.955}
\pndef{e14/frozen-cifar100-10t/uniform/sgd1e-4/shared/normsd}{0.000}
\pndef{e14/frozen-cifar100-10t/uniform/sgd1e-4/shared/probe}{95.0}
\pndef{e14/frozen-cifar100-10t/uniform/sgd1e-4/shared/probeend}{94.8}
\pndef{e14/frozen-cifar100-10t/uniform/sgd1e-4/shared/probeendsd}{0.1}
\pndef{e14/frozen-cifar100-10t/uniform/sgd1e-4/shared/probefinal}{94.8}
\pndef{e14/frozen-cifar100-10t/uniform/sgd1e-4/shared/probefinalsd}{0.1}
\pndef{e14/frozen-cifar100-10t/uniform/sgd1e-4/shared/probesd}{0.1}
\pndef{e14/frozen-cifar100-10t/uniform/sgd1e-4/shared/rec}{13.2}
\pndef{e14/frozen-cifar100-10t/uniform/sgd1e-4/shared/recsd}{3.3}
\pndef{e14/frozen-cifar100-10t/uniform/sgd1e-4/shared/restored}{95.0}
\pndef{e14/frozen-cifar100-10t/uniform/sgd1e-4/shared/restoredsd}{0.1}
\pndef{e14/frozen-cifar100-10t/uniform/sgd1e-4/shared/startnorm}{0.955}
\pndef{e14/frozen-cifar100-10t/uniform/sgd1e-4/shared/startnormsd}{0.000}
\pndef{e14/frozen-cifar100-10t/uniform/sgd1e-4/shared/til}{95.1}
\pndef{e14/frozen-cifar100-10t/uniform/sgd1e-4/shared/tilsd}{0.1}
\pndef{e14/frozen-cifar100-10t/uniform/sgd1e-4/shared/val}{95.2}
\pndef{e14/frozen-cifar100-10t/uniform/sgd1e-4/shared/valsd}{0.1}
\pndef{e14d/finetune-cifar100-10t-alr0.0003/er/shared/adaml21e-4-vs-adamw0.05/acc/ci}{[$-$5.6, $-$3.2]}
\pndef{e14d/finetune-cifar100-10t-alr0.0003/er/shared/adaml21e-4-vs-adamw0.05/acc/diff}{$-$4.4}
\pndef{e14d/finetune-cifar100-10t-alr0.0003/er/shared/adaml21e-4-vs-adamw0.05/acc/hw}{1.2}
\pndef{e14d/finetune-cifar100-10t-alr0.0003/er/shared/adaml21e-4-vs-adamw0.05/acc/n}{3}
\pndef{e14d/finetune-cifar100-10t-alr0.0003/er/shared/adaml21e-4-vs-adamw0.05/acc/p}{0.004}
\pndef{e14d/finetune-cifar100-10t-alr0.0003/er/shared/adaml21e-4-vs-adamw0.05/acc/wins}{0/3}
\pndef{e14d/finetune-cifar100-10t-alr0.0003/er/shared/adaml21e-4-vs-adamw0.05/probe/ci}{[$-$3.0, $-$2.2]}
\pndef{e14d/finetune-cifar100-10t-alr0.0003/er/shared/adaml21e-4-vs-adamw0.05/probe/diff}{$-$2.6}
\pndef{e14d/finetune-cifar100-10t-alr0.0003/er/shared/adaml21e-4-vs-adamw0.05/probe/hw}{0.4}
\pndef{e14d/finetune-cifar100-10t-alr0.0003/er/shared/adaml21e-4-vs-adamw0.05/probe/n}{3}
\pndef{e14d/finetune-cifar100-10t-alr0.0003/er/shared/adaml21e-4-vs-adamw0.05/probe/p}{0.001}
\pndef{e14d/finetune-cifar100-10t-alr0.0003/er/shared/adaml21e-4-vs-adamw0.05/probe/wins}{0/3}
\pndef{e14d/finetune-cifar100-10t-alr0.0003/er/shared/adamw0.05-vs-adaml21e-4/acc/ci}{[$+$3.2, $+$5.6]}
\pndef{e14d/finetune-cifar100-10t-alr0.0003/er/shared/adamw0.05-vs-adaml21e-4/acc/diff}{$+$4.4}
\pndef{e14d/finetune-cifar100-10t-alr0.0003/er/shared/adamw0.05-vs-adaml21e-4/acc/hw}{1.2}
\pndef{e14d/finetune-cifar100-10t-alr0.0003/er/shared/adamw0.05-vs-adaml21e-4/acc/n}{3}
\pndef{e14d/finetune-cifar100-10t-alr0.0003/er/shared/adamw0.05-vs-adaml21e-4/acc/p}{0.004}
\pndef{e14d/finetune-cifar100-10t-alr0.0003/er/shared/adamw0.05-vs-adaml21e-4/acc/wins}{3/3}
\pndef{e14d/finetune-cifar100-10t-alr0.0003/er/shared/adamw0.05-vs-adaml21e-4/probe/ci}{[$+$2.2, $+$3.0]}
\pndef{e14d/finetune-cifar100-10t-alr0.0003/er/shared/adamw0.05-vs-adaml21e-4/probe/diff}{$+$2.6}
\pndef{e14d/finetune-cifar100-10t-alr0.0003/er/shared/adamw0.05-vs-adaml21e-4/probe/hw}{0.4}
\pndef{e14d/finetune-cifar100-10t-alr0.0003/er/shared/adamw0.05-vs-adaml21e-4/probe/n}{3}
\pndef{e14d/finetune-cifar100-10t-alr0.0003/er/shared/adamw0.05-vs-adaml21e-4/probe/p}{0.001}
\pndef{e14d/finetune-cifar100-10t-alr0.0003/er/shared/adamw0.05-vs-adaml21e-4/probe/wins}{3/3}
\pndef{e14d/finetune-cifar100-10t-alr0.0003/uniform/shared/adaml21e-4-vs-adamw0.05/acc/ci}{[$-$57.2, $-$38.4]}
\pndef{e14d/finetune-cifar100-10t-alr0.0003/uniform/shared/adaml21e-4-vs-adamw0.05/acc/diff}{$-$47.8}
\pndef{e14d/finetune-cifar100-10t-alr0.0003/uniform/shared/adaml21e-4-vs-adamw0.05/acc/hw}{9.4}
\pndef{e14d/finetune-cifar100-10t-alr0.0003/uniform/shared/adaml21e-4-vs-adamw0.05/acc/n}{3}
\pndef{e14d/finetune-cifar100-10t-alr0.0003/uniform/shared/adaml21e-4-vs-adamw0.05/acc/p}{0.002}
\pndef{e14d/finetune-cifar100-10t-alr0.0003/uniform/shared/adaml21e-4-vs-adamw0.05/acc/wins}{0/3}
\pndef{e14d/finetune-cifar100-10t-alr0.0003/uniform/shared/adaml21e-4-vs-adamw0.05/probe/ci}{[$-$8.4, $-$6.2]}
\pndef{e14d/finetune-cifar100-10t-alr0.0003/uniform/shared/adaml21e-4-vs-adamw0.05/probe/diff}{$-$7.3}
\pndef{e14d/finetune-cifar100-10t-alr0.0003/uniform/shared/adaml21e-4-vs-adamw0.05/probe/hw}{1.1}
\pndef{e14d/finetune-cifar100-10t-alr0.0003/uniform/shared/adaml21e-4-vs-adamw0.05/probe/n}{3}
\pndef{e14d/finetune-cifar100-10t-alr0.0003/uniform/shared/adaml21e-4-vs-adamw0.05/probe/p}{0.001}
\pndef{e14d/finetune-cifar100-10t-alr0.0003/uniform/shared/adaml21e-4-vs-adamw0.05/probe/wins}{0/3}
\pndef{e14d/finetune-cifar100-10t-alr0.0003/uniform/shared/adamw0.05-vs-adaml21e-4/acc/ci}{[$+$38.4, $+$57.2]}
\pndef{e14d/finetune-cifar100-10t-alr0.0003/uniform/shared/adamw0.05-vs-adaml21e-4/acc/diff}{$+$47.8}
\pndef{e14d/finetune-cifar100-10t-alr0.0003/uniform/shared/adamw0.05-vs-adaml21e-4/acc/hw}{9.4}
\pndef{e14d/finetune-cifar100-10t-alr0.0003/uniform/shared/adamw0.05-vs-adaml21e-4/acc/n}{3}
\pndef{e14d/finetune-cifar100-10t-alr0.0003/uniform/shared/adamw0.05-vs-adaml21e-4/acc/p}{0.002}
\pndef{e14d/finetune-cifar100-10t-alr0.0003/uniform/shared/adamw0.05-vs-adaml21e-4/acc/wins}{3/3}
\pndef{e14d/finetune-cifar100-10t-alr0.0003/uniform/shared/adamw0.05-vs-adaml21e-4/probe/ci}{[$+$6.2, $+$8.4]}
\pndef{e14d/finetune-cifar100-10t-alr0.0003/uniform/shared/adamw0.05-vs-adaml21e-4/probe/diff}{$+$7.3}
\pndef{e14d/finetune-cifar100-10t-alr0.0003/uniform/shared/adamw0.05-vs-adaml21e-4/probe/hw}{1.1}
\pndef{e14d/finetune-cifar100-10t-alr0.0003/uniform/shared/adamw0.05-vs-adaml21e-4/probe/n}{3}
\pndef{e14d/finetune-cifar100-10t-alr0.0003/uniform/shared/adamw0.05-vs-adaml21e-4/probe/p}{0.001}
\pndef{e14d/finetune-cifar100-10t-alr0.0003/uniform/shared/adamw0.05-vs-adaml21e-4/probe/wins}{3/3}
\pndef{e14d/finetune-cifar100-10t-alr3e-05/er/shared/adaml21e-4-vs-adamw0.05/acc/ci}{[$-$2.1, $-$0.6]}
\pndef{e14d/finetune-cifar100-10t-alr3e-05/er/shared/adaml21e-4-vs-adamw0.05/acc/diff}{$-$1.4}
\pndef{e14d/finetune-cifar100-10t-alr3e-05/er/shared/adaml21e-4-vs-adamw0.05/acc/hw}{0.7}
\pndef{e14d/finetune-cifar100-10t-alr3e-05/er/shared/adaml21e-4-vs-adamw0.05/acc/n}{3}
\pndef{e14d/finetune-cifar100-10t-alr3e-05/er/shared/adaml21e-4-vs-adamw0.05/acc/p}{0.014}
\pndef{e14d/finetune-cifar100-10t-alr3e-05/er/shared/adaml21e-4-vs-adamw0.05/acc/wins}{0/3}
\pndef{e14d/finetune-cifar100-10t-alr3e-05/er/shared/adaml21e-4-vs-adamw0.05/probe/ci}{[$-$1.1, $-$0.5]}
\pndef{e14d/finetune-cifar100-10t-alr3e-05/er/shared/adaml21e-4-vs-adamw0.05/probe/diff}{$-$0.8}
\pndef{e14d/finetune-cifar100-10t-alr3e-05/er/shared/adaml21e-4-vs-adamw0.05/probe/hw}{0.3}
\pndef{e14d/finetune-cifar100-10t-alr3e-05/er/shared/adaml21e-4-vs-adamw0.05/probe/n}{3}
\pndef{e14d/finetune-cifar100-10t-alr3e-05/er/shared/adaml21e-4-vs-adamw0.05/probe/p}{0.008}
\pndef{e14d/finetune-cifar100-10t-alr3e-05/er/shared/adaml21e-4-vs-adamw0.05/probe/wins}{0/3}
\pndef{e14d/finetune-cifar100-10t-alr3e-05/er/shared/adamw0.05-vs-adaml21e-4/acc/ci}{[$+$0.6, $+$2.1]}
\pndef{e14d/finetune-cifar100-10t-alr3e-05/er/shared/adamw0.05-vs-adaml21e-4/acc/diff}{$+$1.4}
\pndef{e14d/finetune-cifar100-10t-alr3e-05/er/shared/adamw0.05-vs-adaml21e-4/acc/hw}{0.7}
\pndef{e14d/finetune-cifar100-10t-alr3e-05/er/shared/adamw0.05-vs-adaml21e-4/acc/n}{3}
\pndef{e14d/finetune-cifar100-10t-alr3e-05/er/shared/adamw0.05-vs-adaml21e-4/acc/p}{0.014}
\pndef{e14d/finetune-cifar100-10t-alr3e-05/er/shared/adamw0.05-vs-adaml21e-4/acc/wins}{3/3}
\pndef{e14d/finetune-cifar100-10t-alr3e-05/er/shared/adamw0.05-vs-adaml21e-4/probe/ci}{[$+$0.5, $+$1.1]}
\pndef{e14d/finetune-cifar100-10t-alr3e-05/er/shared/adamw0.05-vs-adaml21e-4/probe/diff}{$+$0.8}
\pndef{e14d/finetune-cifar100-10t-alr3e-05/er/shared/adamw0.05-vs-adaml21e-4/probe/hw}{0.3}
\pndef{e14d/finetune-cifar100-10t-alr3e-05/er/shared/adamw0.05-vs-adaml21e-4/probe/n}{3}
\pndef{e14d/finetune-cifar100-10t-alr3e-05/er/shared/adamw0.05-vs-adaml21e-4/probe/p}{0.008}
\pndef{e14d/finetune-cifar100-10t-alr3e-05/er/shared/adamw0.05-vs-adaml21e-4/probe/wins}{3/3}
\pndef{e14d/finetune-cifar100-10t-alr3e-05/uniform/shared/adaml21e-4-vs-adamw0.05/acc/ci}{[$-$55.3, $-$42.7]}
\pndef{e14d/finetune-cifar100-10t-alr3e-05/uniform/shared/adaml21e-4-vs-adamw0.05/acc/diff}{$-$49.0}
\pndef{e14d/finetune-cifar100-10t-alr3e-05/uniform/shared/adaml21e-4-vs-adamw0.05/acc/hw}{6.3}
\pndef{e14d/finetune-cifar100-10t-alr3e-05/uniform/shared/adaml21e-4-vs-adamw0.05/acc/n}{3}
\pndef{e14d/finetune-cifar100-10t-alr3e-05/uniform/shared/adaml21e-4-vs-adamw0.05/acc/p}{$<$0.001}
\pndef{e14d/finetune-cifar100-10t-alr3e-05/uniform/shared/adaml21e-4-vs-adamw0.05/acc/wins}{0/3}
\pndef{e14d/finetune-cifar100-10t-alr3e-05/uniform/shared/adaml21e-4-vs-adamw0.05/probe/ci}{[$-$4.1, $-$3.0]}
\pndef{e14d/finetune-cifar100-10t-alr3e-05/uniform/shared/adaml21e-4-vs-adamw0.05/probe/diff}{$-$3.5}
\pndef{e14d/finetune-cifar100-10t-alr3e-05/uniform/shared/adaml21e-4-vs-adamw0.05/probe/hw}{0.6}
\pndef{e14d/finetune-cifar100-10t-alr3e-05/uniform/shared/adaml21e-4-vs-adamw0.05/probe/n}{3}
\pndef{e14d/finetune-cifar100-10t-alr3e-05/uniform/shared/adaml21e-4-vs-adamw0.05/probe/p}{0.001}
\pndef{e14d/finetune-cifar100-10t-alr3e-05/uniform/shared/adaml21e-4-vs-adamw0.05/probe/wins}{0/3}
\pndef{e14d/finetune-cifar100-10t-alr3e-05/uniform/shared/adamw0.05-vs-adaml21e-4/acc/ci}{[$+$42.7, $+$55.3]}
\pndef{e14d/finetune-cifar100-10t-alr3e-05/uniform/shared/adamw0.05-vs-adaml21e-4/acc/diff}{$+$49.0}
\pndef{e14d/finetune-cifar100-10t-alr3e-05/uniform/shared/adamw0.05-vs-adaml21e-4/acc/hw}{6.3}
\pndef{e14d/finetune-cifar100-10t-alr3e-05/uniform/shared/adamw0.05-vs-adaml21e-4/acc/n}{3}
\pndef{e14d/finetune-cifar100-10t-alr3e-05/uniform/shared/adamw0.05-vs-adaml21e-4/acc/p}{$<$0.001}
\pndef{e14d/finetune-cifar100-10t-alr3e-05/uniform/shared/adamw0.05-vs-adaml21e-4/acc/wins}{3/3}
\pndef{e14d/finetune-cifar100-10t-alr3e-05/uniform/shared/adamw0.05-vs-adaml21e-4/probe/ci}{[$+$3.0, $+$4.1]}
\pndef{e14d/finetune-cifar100-10t-alr3e-05/uniform/shared/adamw0.05-vs-adaml21e-4/probe/diff}{$+$3.5}
\pndef{e14d/finetune-cifar100-10t-alr3e-05/uniform/shared/adamw0.05-vs-adaml21e-4/probe/hw}{0.6}
\pndef{e14d/finetune-cifar100-10t-alr3e-05/uniform/shared/adamw0.05-vs-adaml21e-4/probe/n}{3}
\pndef{e14d/finetune-cifar100-10t-alr3e-05/uniform/shared/adamw0.05-vs-adaml21e-4/probe/p}{0.001}
\pndef{e14d/finetune-cifar100-10t-alr3e-05/uniform/shared/adamw0.05-vs-adaml21e-4/probe/wins}{3/3}
\pndef{e14d/finetune-cifar100-10t-cil/er/shared/adam0-vs-adaml21e-4/acc/ci}{[$+$4.3, $+$6.6]}
\pndef{e14d/finetune-cifar100-10t-cil/er/shared/adam0-vs-adaml21e-4/acc/diff}{$+$5.4}
\pndef{e14d/finetune-cifar100-10t-cil/er/shared/adam0-vs-adaml21e-4/acc/hw}{1.1}
\pndef{e14d/finetune-cifar100-10t-cil/er/shared/adam0-vs-adaml21e-4/acc/n}{3}
\pndef{e14d/finetune-cifar100-10t-cil/er/shared/adam0-vs-adaml21e-4/acc/p}{0.002}
\pndef{e14d/finetune-cifar100-10t-cil/er/shared/adam0-vs-adaml21e-4/acc/wins}{3/3}
\pndef{e14d/finetune-cifar100-10t-cil/er/shared/adam0-vs-adaml21e-4/probe/ci}{[$+$0.4, $+$1.0]}
\pndef{e14d/finetune-cifar100-10t-cil/er/shared/adam0-vs-adaml21e-4/probe/diff}{$+$0.7}
\pndef{e14d/finetune-cifar100-10t-cil/er/shared/adam0-vs-adaml21e-4/probe/hw}{0.3}
\pndef{e14d/finetune-cifar100-10t-cil/er/shared/adam0-vs-adaml21e-4/probe/n}{3}
\pndef{e14d/finetune-cifar100-10t-cil/er/shared/adam0-vs-adaml21e-4/probe/p}{0.011}
\pndef{e14d/finetune-cifar100-10t-cil/er/shared/adam0-vs-adaml21e-4/probe/wins}{3/3}
\pndef{e14d/finetune-cifar100-10t-cil/er/shared/adam0-vs-adamw0.05/acc/ci}{[$-$0.3, $+$0.9]}
\pndef{e14d/finetune-cifar100-10t-cil/er/shared/adam0-vs-adamw0.05/acc/diff}{$+$0.3}
\pndef{e14d/finetune-cifar100-10t-cil/er/shared/adam0-vs-adamw0.05/acc/hw}{0.6}
\pndef{e14d/finetune-cifar100-10t-cil/er/shared/adam0-vs-adamw0.05/acc/n}{3}
\pndef{e14d/finetune-cifar100-10t-cil/er/shared/adam0-vs-adamw0.05/acc/p}{0.179}
\pndef{e14d/finetune-cifar100-10t-cil/er/shared/adam0-vs-adamw0.05/acc/wins}{3/3}
\pndef{e14d/finetune-cifar100-10t-cil/er/shared/adam0-vs-adamw0.05/probe/ci}{[$-$0.4, $+$0.1]}
\pndef{e14d/finetune-cifar100-10t-cil/er/shared/adam0-vs-adamw0.05/probe/diff}{$-$0.2}
\pndef{e14d/finetune-cifar100-10t-cil/er/shared/adam0-vs-adamw0.05/probe/hw}{0.3}
\pndef{e14d/finetune-cifar100-10t-cil/er/shared/adam0-vs-adamw0.05/probe/n}{3}
\pndef{e14d/finetune-cifar100-10t-cil/er/shared/adam0-vs-adamw0.05/probe/p}{0.153}
\pndef{e14d/finetune-cifar100-10t-cil/er/shared/adam0-vs-adamw0.05/probe/wins}{0/3}
\pndef{e14d/finetune-cifar100-10t-cil/er/shared/adaml21e-4-vs-adam0/acc/ci}{[$-$6.6, $-$4.3]}
\pndef{e14d/finetune-cifar100-10t-cil/er/shared/adaml21e-4-vs-adam0/acc/diff}{$-$5.4}
\pndef{e14d/finetune-cifar100-10t-cil/er/shared/adaml21e-4-vs-adam0/acc/hw}{1.1}
\pndef{e14d/finetune-cifar100-10t-cil/er/shared/adaml21e-4-vs-adam0/acc/n}{3}
\pndef{e14d/finetune-cifar100-10t-cil/er/shared/adaml21e-4-vs-adam0/acc/p}{0.002}
\pndef{e14d/finetune-cifar100-10t-cil/er/shared/adaml21e-4-vs-adam0/acc/wins}{0/3}
\pndef{e14d/finetune-cifar100-10t-cil/er/shared/adaml21e-4-vs-adam0/probe/ci}{[$-$1.0, $-$0.4]}
\pndef{e14d/finetune-cifar100-10t-cil/er/shared/adaml21e-4-vs-adam0/probe/diff}{$-$0.7}
\pndef{e14d/finetune-cifar100-10t-cil/er/shared/adaml21e-4-vs-adam0/probe/hw}{0.3}
\pndef{e14d/finetune-cifar100-10t-cil/er/shared/adaml21e-4-vs-adam0/probe/n}{3}
\pndef{e14d/finetune-cifar100-10t-cil/er/shared/adaml21e-4-vs-adam0/probe/p}{0.011}
\pndef{e14d/finetune-cifar100-10t-cil/er/shared/adaml21e-4-vs-adam0/probe/wins}{0/3}
\pndef{e14d/finetune-cifar100-10t-cil/er/shared/adaml21e-4-vs-adamw0.05/acc/ci}{[$-$6.0, $-$4.3]}
\pndef{e14d/finetune-cifar100-10t-cil/er/shared/adaml21e-4-vs-adamw0.05/acc/diff}{$-$5.1}
\pndef{e14d/finetune-cifar100-10t-cil/er/shared/adaml21e-4-vs-adamw0.05/acc/hw}{0.8}
\pndef{e14d/finetune-cifar100-10t-cil/er/shared/adaml21e-4-vs-adamw0.05/acc/n}{3}
\pndef{e14d/finetune-cifar100-10t-cil/er/shared/adaml21e-4-vs-adamw0.05/acc/p}{0.001}
\pndef{e14d/finetune-cifar100-10t-cil/er/shared/adaml21e-4-vs-adamw0.05/acc/wins}{0/3}
\pndef{e14d/finetune-cifar100-10t-cil/er/shared/adaml21e-4-vs-adamw0.05/probe/ci}{[$-$1.0, $-$0.6]}
\pndef{e14d/finetune-cifar100-10t-cil/er/shared/adaml21e-4-vs-adamw0.05/probe/diff}{$-$0.8}
\pndef{e14d/finetune-cifar100-10t-cil/er/shared/adaml21e-4-vs-adamw0.05/probe/hw}{0.2}
\pndef{e14d/finetune-cifar100-10t-cil/er/shared/adaml21e-4-vs-adamw0.05/probe/n}{3}
\pndef{e14d/finetune-cifar100-10t-cil/er/shared/adaml21e-4-vs-adamw0.05/probe/p}{0.002}
\pndef{e14d/finetune-cifar100-10t-cil/er/shared/adaml21e-4-vs-adamw0.05/probe/wins}{0/3}
\pndef{e14d/finetune-cifar100-10t-cil/er/shared/adamw0.05-vs-adam0/acc/ci}{[$-$0.9, $+$0.3]}
\pndef{e14d/finetune-cifar100-10t-cil/er/shared/adamw0.05-vs-adam0/acc/diff}{$-$0.3}
\pndef{e14d/finetune-cifar100-10t-cil/er/shared/adamw0.05-vs-adam0/acc/hw}{0.6}
\pndef{e14d/finetune-cifar100-10t-cil/er/shared/adamw0.05-vs-adam0/acc/n}{3}
\pndef{e14d/finetune-cifar100-10t-cil/er/shared/adamw0.05-vs-adam0/acc/p}{0.179}
\pndef{e14d/finetune-cifar100-10t-cil/er/shared/adamw0.05-vs-adam0/acc/wins}{0/3}
\pndef{e14d/finetune-cifar100-10t-cil/er/shared/adamw0.05-vs-adam0/probe/ci}{[$-$0.1, $+$0.4]}
\pndef{e14d/finetune-cifar100-10t-cil/er/shared/adamw0.05-vs-adam0/probe/diff}{$+$0.2}
\pndef{e14d/finetune-cifar100-10t-cil/er/shared/adamw0.05-vs-adam0/probe/hw}{0.3}
\pndef{e14d/finetune-cifar100-10t-cil/er/shared/adamw0.05-vs-adam0/probe/n}{3}
\pndef{e14d/finetune-cifar100-10t-cil/er/shared/adamw0.05-vs-adam0/probe/p}{0.153}
\pndef{e14d/finetune-cifar100-10t-cil/er/shared/adamw0.05-vs-adam0/probe/wins}{3/3}
\pndef{e14d/finetune-cifar100-10t-cil/er/shared/adamw0.05-vs-adaml21e-4/acc/ci}{[$+$4.3, $+$6.0]}
\pndef{e14d/finetune-cifar100-10t-cil/er/shared/adamw0.05-vs-adaml21e-4/acc/diff}{$+$5.1}
\pndef{e14d/finetune-cifar100-10t-cil/er/shared/adamw0.05-vs-adaml21e-4/acc/hw}{0.8}
\pndef{e14d/finetune-cifar100-10t-cil/er/shared/adamw0.05-vs-adaml21e-4/acc/n}{3}
\pndef{e14d/finetune-cifar100-10t-cil/er/shared/adamw0.05-vs-adaml21e-4/acc/p}{0.001}
\pndef{e14d/finetune-cifar100-10t-cil/er/shared/adamw0.05-vs-adaml21e-4/acc/wins}{3/3}
\pndef{e14d/finetune-cifar100-10t-cil/er/shared/adamw0.05-vs-adaml21e-4/probe/ci}{[$+$0.6, $+$1.0]}
\pndef{e14d/finetune-cifar100-10t-cil/er/shared/adamw0.05-vs-adaml21e-4/probe/diff}{$+$0.8}
\pndef{e14d/finetune-cifar100-10t-cil/er/shared/adamw0.05-vs-adaml21e-4/probe/hw}{0.2}
\pndef{e14d/finetune-cifar100-10t-cil/er/shared/adamw0.05-vs-adaml21e-4/probe/n}{3}
\pndef{e14d/finetune-cifar100-10t-cil/er/shared/adamw0.05-vs-adaml21e-4/probe/p}{0.002}
\pndef{e14d/finetune-cifar100-10t-cil/er/shared/adamw0.05-vs-adaml21e-4/probe/wins}{3/3}
\pndef{e14d/finetune-cifar100-10t-cil/er/shared_reinit/adam0-vs-adaml21e-4/acc/ci}{[$-$0.6, $+$4.4]}
\pndef{e14d/finetune-cifar100-10t-cil/er/shared_reinit/adam0-vs-adaml21e-4/acc/diff}{$+$1.9}
\pndef{e14d/finetune-cifar100-10t-cil/er/shared_reinit/adam0-vs-adaml21e-4/acc/hw}{2.5}
\pndef{e14d/finetune-cifar100-10t-cil/er/shared_reinit/adam0-vs-adaml21e-4/acc/n}{3}
\pndef{e14d/finetune-cifar100-10t-cil/er/shared_reinit/adam0-vs-adaml21e-4/acc/p}{0.082}
\pndef{e14d/finetune-cifar100-10t-cil/er/shared_reinit/adam0-vs-adaml21e-4/acc/wins}{3/3}
\pndef{e14d/finetune-cifar100-10t-cil/er/shared_reinit/adam0-vs-adaml21e-4/probe/ci}{[$+$0.1, $+$0.2]}
\pndef{e14d/finetune-cifar100-10t-cil/er/shared_reinit/adam0-vs-adaml21e-4/probe/diff}{$+$0.1}
\pndef{e14d/finetune-cifar100-10t-cil/er/shared_reinit/adam0-vs-adaml21e-4/probe/hw}{0.1}
\pndef{e14d/finetune-cifar100-10t-cil/er/shared_reinit/adam0-vs-adaml21e-4/probe/n}{3}
\pndef{e14d/finetune-cifar100-10t-cil/er/shared_reinit/adam0-vs-adaml21e-4/probe/p}{0.017}
\pndef{e14d/finetune-cifar100-10t-cil/er/shared_reinit/adam0-vs-adaml21e-4/probe/wins}{3/3}
\pndef{e14d/finetune-cifar100-10t-cil/er/shared_reinit/adam0-vs-adamw0.05/acc/ci}{[$-$3.3, $+$2.3]}
\pndef{e14d/finetune-cifar100-10t-cil/er/shared_reinit/adam0-vs-adamw0.05/acc/diff}{$-$0.5}
\pndef{e14d/finetune-cifar100-10t-cil/er/shared_reinit/adam0-vs-adamw0.05/acc/hw}{2.8}
\pndef{e14d/finetune-cifar100-10t-cil/er/shared_reinit/adam0-vs-adamw0.05/acc/n}{3}
\pndef{e14d/finetune-cifar100-10t-cil/er/shared_reinit/adam0-vs-adamw0.05/acc/p}{0.513}
\pndef{e14d/finetune-cifar100-10t-cil/er/shared_reinit/adam0-vs-adamw0.05/acc/wins}{1/3}
\pndef{e14d/finetune-cifar100-10t-cil/er/shared_reinit/adam0-vs-adamw0.05/probe/ci}{[$-$0.7, $+$0.2]}
\pndef{e14d/finetune-cifar100-10t-cil/er/shared_reinit/adam0-vs-adamw0.05/probe/diff}{$-$0.3}
\pndef{e14d/finetune-cifar100-10t-cil/er/shared_reinit/adam0-vs-adamw0.05/probe/hw}{0.4}
\pndef{e14d/finetune-cifar100-10t-cil/er/shared_reinit/adam0-vs-adamw0.05/probe/n}{3}
\pndef{e14d/finetune-cifar100-10t-cil/er/shared_reinit/adam0-vs-adamw0.05/probe/p}{0.120}
\pndef{e14d/finetune-cifar100-10t-cil/er/shared_reinit/adam0-vs-adamw0.05/probe/wins}{0/3}
\pndef{e14d/finetune-cifar100-10t-cil/er/shared_reinit/adaml21e-4-vs-adam0/acc/ci}{[$-$4.4, $+$0.6]}
\pndef{e14d/finetune-cifar100-10t-cil/er/shared_reinit/adaml21e-4-vs-adam0/acc/diff}{$-$1.9}
\pndef{e14d/finetune-cifar100-10t-cil/er/shared_reinit/adaml21e-4-vs-adam0/acc/hw}{2.5}
\pndef{e14d/finetune-cifar100-10t-cil/er/shared_reinit/adaml21e-4-vs-adam0/acc/n}{3}
\pndef{e14d/finetune-cifar100-10t-cil/er/shared_reinit/adaml21e-4-vs-adam0/acc/p}{0.082}
\pndef{e14d/finetune-cifar100-10t-cil/er/shared_reinit/adaml21e-4-vs-adam0/acc/wins}{0/3}
\pndef{e14d/finetune-cifar100-10t-cil/er/shared_reinit/adaml21e-4-vs-adam0/probe/ci}{[$-$0.2, $-$0.1]}
\pndef{e14d/finetune-cifar100-10t-cil/er/shared_reinit/adaml21e-4-vs-adam0/probe/diff}{$-$0.1}
\pndef{e14d/finetune-cifar100-10t-cil/er/shared_reinit/adaml21e-4-vs-adam0/probe/hw}{0.1}
\pndef{e14d/finetune-cifar100-10t-cil/er/shared_reinit/adaml21e-4-vs-adam0/probe/n}{3}
\pndef{e14d/finetune-cifar100-10t-cil/er/shared_reinit/adaml21e-4-vs-adam0/probe/p}{0.017}
\pndef{e14d/finetune-cifar100-10t-cil/er/shared_reinit/adaml21e-4-vs-adam0/probe/wins}{0/3}
\pndef{e14d/finetune-cifar100-10t-cil/er/shared_reinit/adaml21e-4-vs-adamw0.05/acc/ci}{[$-$2.8, $-$2.1]}
\pndef{e14d/finetune-cifar100-10t-cil/er/shared_reinit/adaml21e-4-vs-adamw0.05/acc/diff}{$-$2.4}
\pndef{e14d/finetune-cifar100-10t-cil/er/shared_reinit/adaml21e-4-vs-adamw0.05/acc/hw}{0.3}
\pndef{e14d/finetune-cifar100-10t-cil/er/shared_reinit/adaml21e-4-vs-adamw0.05/acc/n}{3}
\pndef{e14d/finetune-cifar100-10t-cil/er/shared_reinit/adaml21e-4-vs-adamw0.05/acc/p}{0.001}
\pndef{e14d/finetune-cifar100-10t-cil/er/shared_reinit/adaml21e-4-vs-adamw0.05/acc/wins}{0/3}
\pndef{e14d/finetune-cifar100-10t-cil/er/shared_reinit/adaml21e-4-vs-adamw0.05/probe/ci}{[$-$0.8, 0.0]}
\pndef{e14d/finetune-cifar100-10t-cil/er/shared_reinit/adaml21e-4-vs-adamw0.05/probe/diff}{$-$0.4}
\pndef{e14d/finetune-cifar100-10t-cil/er/shared_reinit/adaml21e-4-vs-adamw0.05/probe/hw}{0.4}
\pndef{e14d/finetune-cifar100-10t-cil/er/shared_reinit/adaml21e-4-vs-adamw0.05/probe/n}{3}
\pndef{e14d/finetune-cifar100-10t-cil/er/shared_reinit/adaml21e-4-vs-adamw0.05/probe/p}{0.045}
\pndef{e14d/finetune-cifar100-10t-cil/er/shared_reinit/adaml21e-4-vs-adamw0.05/probe/wins}{0/3}
\pndef{e14d/finetune-cifar100-10t-cil/er/shared_reinit/adamw0.05-vs-adam0/acc/ci}{[$-$2.3, $+$3.3]}
\pndef{e14d/finetune-cifar100-10t-cil/er/shared_reinit/adamw0.05-vs-adam0/acc/diff}{$+$0.5}
\pndef{e14d/finetune-cifar100-10t-cil/er/shared_reinit/adamw0.05-vs-adam0/acc/hw}{2.8}
\pndef{e14d/finetune-cifar100-10t-cil/er/shared_reinit/adamw0.05-vs-adam0/acc/n}{3}
\pndef{e14d/finetune-cifar100-10t-cil/er/shared_reinit/adamw0.05-vs-adam0/acc/p}{0.513}
\pndef{e14d/finetune-cifar100-10t-cil/er/shared_reinit/adamw0.05-vs-adam0/acc/wins}{2/3}
\pndef{e14d/finetune-cifar100-10t-cil/er/shared_reinit/adamw0.05-vs-adam0/probe/ci}{[$-$0.2, $+$0.7]}
\pndef{e14d/finetune-cifar100-10t-cil/er/shared_reinit/adamw0.05-vs-adam0/probe/diff}{$+$0.3}
\pndef{e14d/finetune-cifar100-10t-cil/er/shared_reinit/adamw0.05-vs-adam0/probe/hw}{0.4}
\pndef{e14d/finetune-cifar100-10t-cil/er/shared_reinit/adamw0.05-vs-adam0/probe/n}{3}
\pndef{e14d/finetune-cifar100-10t-cil/er/shared_reinit/adamw0.05-vs-adam0/probe/p}{0.120}
\pndef{e14d/finetune-cifar100-10t-cil/er/shared_reinit/adamw0.05-vs-adam0/probe/wins}{3/3}
\pndef{e14d/finetune-cifar100-10t-cil/er/shared_reinit/adamw0.05-vs-adaml21e-4/acc/ci}{[$+$2.1, $+$2.8]}
\pndef{e14d/finetune-cifar100-10t-cil/er/shared_reinit/adamw0.05-vs-adaml21e-4/acc/diff}{$+$2.4}
\pndef{e14d/finetune-cifar100-10t-cil/er/shared_reinit/adamw0.05-vs-adaml21e-4/acc/hw}{0.3}
\pndef{e14d/finetune-cifar100-10t-cil/er/shared_reinit/adamw0.05-vs-adaml21e-4/acc/n}{3}
\pndef{e14d/finetune-cifar100-10t-cil/er/shared_reinit/adamw0.05-vs-adaml21e-4/acc/p}{0.001}
\pndef{e14d/finetune-cifar100-10t-cil/er/shared_reinit/adamw0.05-vs-adaml21e-4/acc/wins}{3/3}
\pndef{e14d/finetune-cifar100-10t-cil/er/shared_reinit/adamw0.05-vs-adaml21e-4/probe/ci}{[0.0, $+$0.8]}
\pndef{e14d/finetune-cifar100-10t-cil/er/shared_reinit/adamw0.05-vs-adaml21e-4/probe/diff}{$+$0.4}
\pndef{e14d/finetune-cifar100-10t-cil/er/shared_reinit/adamw0.05-vs-adaml21e-4/probe/hw}{0.4}
\pndef{e14d/finetune-cifar100-10t-cil/er/shared_reinit/adamw0.05-vs-adaml21e-4/probe/n}{3}
\pndef{e14d/finetune-cifar100-10t-cil/er/shared_reinit/adamw0.05-vs-adaml21e-4/probe/p}{0.045}
\pndef{e14d/finetune-cifar100-10t-cil/er/shared_reinit/adamw0.05-vs-adaml21e-4/probe/wins}{3/3}
\pndef{e14d/finetune-cifar100-10t-keep/er/shared/adam0-vs-adaml21e-4/acc/ci}{[$-$0.2, $+$1.2]}
\pndef{e14d/finetune-cifar100-10t-keep/er/shared/adam0-vs-adaml21e-4/acc/diff}{$+$0.5}
\pndef{e14d/finetune-cifar100-10t-keep/er/shared/adam0-vs-adaml21e-4/acc/hw}{0.7}
\pndef{e14d/finetune-cifar100-10t-keep/er/shared/adam0-vs-adaml21e-4/acc/n}{3}
\pndef{e14d/finetune-cifar100-10t-keep/er/shared/adam0-vs-adaml21e-4/acc/p}{0.092}
\pndef{e14d/finetune-cifar100-10t-keep/er/shared/adam0-vs-adaml21e-4/acc/wins}{3/3}
\pndef{e14d/finetune-cifar100-10t-keep/er/shared/adam0-vs-adaml21e-4/probe/ci}{[$-$0.3, $+$1.0]}
\pndef{e14d/finetune-cifar100-10t-keep/er/shared/adam0-vs-adaml21e-4/probe/diff}{$+$0.3}
\pndef{e14d/finetune-cifar100-10t-keep/er/shared/adam0-vs-adaml21e-4/probe/hw}{0.7}
\pndef{e14d/finetune-cifar100-10t-keep/er/shared/adam0-vs-adaml21e-4/probe/n}{3}
\pndef{e14d/finetune-cifar100-10t-keep/er/shared/adam0-vs-adaml21e-4/probe/p}{0.178}
\pndef{e14d/finetune-cifar100-10t-keep/er/shared/adam0-vs-adaml21e-4/probe/wins}{3/3}
\pndef{e14d/finetune-cifar100-10t-keep/er/shared/adam0-vs-adamw0.05/acc/ci}{[$-$0.4, $+$0.3]}
\pndef{e14d/finetune-cifar100-10t-keep/er/shared/adam0-vs-adamw0.05/acc/diff}{0.0}
\pndef{e14d/finetune-cifar100-10t-keep/er/shared/adam0-vs-adamw0.05/acc/hw}{0.4}
\pndef{e14d/finetune-cifar100-10t-keep/er/shared/adam0-vs-adamw0.05/acc/n}{3}
\pndef{e14d/finetune-cifar100-10t-keep/er/shared/adam0-vs-adamw0.05/acc/p}{0.730}
\pndef{e14d/finetune-cifar100-10t-keep/er/shared/adam0-vs-adamw0.05/acc/wins}{1/3}
\pndef{e14d/finetune-cifar100-10t-keep/er/shared/adam0-vs-adamw0.05/probe/ci}{[$-$0.5, $+$0.3]}
\pndef{e14d/finetune-cifar100-10t-keep/er/shared/adam0-vs-adamw0.05/probe/diff}{$-$0.1}
\pndef{e14d/finetune-cifar100-10t-keep/er/shared/adam0-vs-adamw0.05/probe/hw}{0.4}
\pndef{e14d/finetune-cifar100-10t-keep/er/shared/adam0-vs-adamw0.05/probe/n}{3}
\pndef{e14d/finetune-cifar100-10t-keep/er/shared/adam0-vs-adamw0.05/probe/p}{0.457}
\pndef{e14d/finetune-cifar100-10t-keep/er/shared/adam0-vs-adamw0.05/probe/wins}{1/3}
\pndef{e14d/finetune-cifar100-10t-keep/er/shared/adaml21e-4-vs-adam0/acc/ci}{[$-$1.2, $+$0.2]}
\pndef{e14d/finetune-cifar100-10t-keep/er/shared/adaml21e-4-vs-adam0/acc/diff}{$-$0.5}
\pndef{e14d/finetune-cifar100-10t-keep/er/shared/adaml21e-4-vs-adam0/acc/hw}{0.7}
\pndef{e14d/finetune-cifar100-10t-keep/er/shared/adaml21e-4-vs-adam0/acc/n}{3}
\pndef{e14d/finetune-cifar100-10t-keep/er/shared/adaml21e-4-vs-adam0/acc/p}{0.092}
\pndef{e14d/finetune-cifar100-10t-keep/er/shared/adaml21e-4-vs-adam0/acc/wins}{0/3}
\pndef{e14d/finetune-cifar100-10t-keep/er/shared/adaml21e-4-vs-adam0/probe/ci}{[$-$1.0, $+$0.3]}
\pndef{e14d/finetune-cifar100-10t-keep/er/shared/adaml21e-4-vs-adam0/probe/diff}{$-$0.3}
\pndef{e14d/finetune-cifar100-10t-keep/er/shared/adaml21e-4-vs-adam0/probe/hw}{0.7}
\pndef{e14d/finetune-cifar100-10t-keep/er/shared/adaml21e-4-vs-adam0/probe/n}{3}
\pndef{e14d/finetune-cifar100-10t-keep/er/shared/adaml21e-4-vs-adam0/probe/p}{0.178}
\pndef{e14d/finetune-cifar100-10t-keep/er/shared/adaml21e-4-vs-adam0/probe/wins}{0/3}
\pndef{e14d/finetune-cifar100-10t-keep/er/shared/adaml21e-4-vs-adamw0.05/acc/ci}{[$-$1.5, $+$0.4]}
\pndef{e14d/finetune-cifar100-10t-keep/er/shared/adaml21e-4-vs-adamw0.05/acc/diff}{$-$0.5}
\pndef{e14d/finetune-cifar100-10t-keep/er/shared/adaml21e-4-vs-adamw0.05/acc/hw}{0.9}
\pndef{e14d/finetune-cifar100-10t-keep/er/shared/adaml21e-4-vs-adamw0.05/acc/n}{3}
\pndef{e14d/finetune-cifar100-10t-keep/er/shared/adaml21e-4-vs-adamw0.05/acc/p}{0.129}
\pndef{e14d/finetune-cifar100-10t-keep/er/shared/adaml21e-4-vs-adamw0.05/acc/wins}{0/3}
\pndef{e14d/finetune-cifar100-10t-keep/er/shared/adaml21e-4-vs-adamw0.05/probe/ci}{[$-$0.8, $+$0.1]}
\pndef{e14d/finetune-cifar100-10t-keep/er/shared/adaml21e-4-vs-adamw0.05/probe/diff}{$-$0.4}
\pndef{e14d/finetune-cifar100-10t-keep/er/shared/adaml21e-4-vs-adamw0.05/probe/hw}{0.4}
\pndef{e14d/finetune-cifar100-10t-keep/er/shared/adaml21e-4-vs-adamw0.05/probe/n}{3}
\pndef{e14d/finetune-cifar100-10t-keep/er/shared/adaml21e-4-vs-adamw0.05/probe/p}{0.063}
\pndef{e14d/finetune-cifar100-10t-keep/er/shared/adaml21e-4-vs-adamw0.05/probe/wins}{0/3}
\pndef{e14d/finetune-cifar100-10t-keep/er/shared/adamw0.05-vs-adam0/acc/ci}{[$-$0.3, $+$0.4]}
\pndef{e14d/finetune-cifar100-10t-keep/er/shared/adamw0.05-vs-adam0/acc/diff}{0.0}
\pndef{e14d/finetune-cifar100-10t-keep/er/shared/adamw0.05-vs-adam0/acc/hw}{0.4}
\pndef{e14d/finetune-cifar100-10t-keep/er/shared/adamw0.05-vs-adam0/acc/n}{3}
\pndef{e14d/finetune-cifar100-10t-keep/er/shared/adamw0.05-vs-adam0/acc/p}{0.730}
\pndef{e14d/finetune-cifar100-10t-keep/er/shared/adamw0.05-vs-adam0/acc/wins}{2/3}
\pndef{e14d/finetune-cifar100-10t-keep/er/shared/adamw0.05-vs-adam0/probe/ci}{[$-$0.3, $+$0.5]}
\pndef{e14d/finetune-cifar100-10t-keep/er/shared/adamw0.05-vs-adam0/probe/diff}{$+$0.1}
\pndef{e14d/finetune-cifar100-10t-keep/er/shared/adamw0.05-vs-adam0/probe/hw}{0.4}
\pndef{e14d/finetune-cifar100-10t-keep/er/shared/adamw0.05-vs-adam0/probe/n}{3}
\pndef{e14d/finetune-cifar100-10t-keep/er/shared/adamw0.05-vs-adam0/probe/p}{0.457}
\pndef{e14d/finetune-cifar100-10t-keep/er/shared/adamw0.05-vs-adam0/probe/wins}{2/3}
\pndef{e14d/finetune-cifar100-10t-keep/er/shared/adamw0.05-vs-adaml21e-4/acc/ci}{[$-$0.4, $+$1.5]}
\pndef{e14d/finetune-cifar100-10t-keep/er/shared/adamw0.05-vs-adaml21e-4/acc/diff}{$+$0.5}
\pndef{e14d/finetune-cifar100-10t-keep/er/shared/adamw0.05-vs-adaml21e-4/acc/hw}{0.9}
\pndef{e14d/finetune-cifar100-10t-keep/er/shared/adamw0.05-vs-adaml21e-4/acc/n}{3}
\pndef{e14d/finetune-cifar100-10t-keep/er/shared/adamw0.05-vs-adaml21e-4/acc/p}{0.129}
\pndef{e14d/finetune-cifar100-10t-keep/er/shared/adamw0.05-vs-adaml21e-4/acc/wins}{3/3}
\pndef{e14d/finetune-cifar100-10t-keep/er/shared/adamw0.05-vs-adaml21e-4/probe/ci}{[$-$0.1, $+$0.8]}
\pndef{e14d/finetune-cifar100-10t-keep/er/shared/adamw0.05-vs-adaml21e-4/probe/diff}{$+$0.4}
\pndef{e14d/finetune-cifar100-10t-keep/er/shared/adamw0.05-vs-adaml21e-4/probe/hw}{0.4}
\pndef{e14d/finetune-cifar100-10t-keep/er/shared/adamw0.05-vs-adaml21e-4/probe/n}{3}
\pndef{e14d/finetune-cifar100-10t-keep/er/shared/adamw0.05-vs-adaml21e-4/probe/p}{0.063}
\pndef{e14d/finetune-cifar100-10t-keep/er/shared/adamw0.05-vs-adaml21e-4/probe/wins}{3/3}
\pndef{e14d/finetune-cifar100-10t-keep/uniform/shared/adam0-vs-adaml21e-4/acc/ci}{[$-$1.4, $+$5.1]}
\pndef{e14d/finetune-cifar100-10t-keep/uniform/shared/adam0-vs-adaml21e-4/acc/diff}{$+$1.8}
\pndef{e14d/finetune-cifar100-10t-keep/uniform/shared/adam0-vs-adaml21e-4/acc/hw}{3.3}
\pndef{e14d/finetune-cifar100-10t-keep/uniform/shared/adam0-vs-adaml21e-4/acc/n}{3}
\pndef{e14d/finetune-cifar100-10t-keep/uniform/shared/adam0-vs-adaml21e-4/acc/p}{0.138}
\pndef{e14d/finetune-cifar100-10t-keep/uniform/shared/adam0-vs-adaml21e-4/acc/wins}{3/3}
\pndef{e14d/finetune-cifar100-10t-keep/uniform/shared/adam0-vs-adaml21e-4/probe/ci}{[$-$0.3, $+$1.2]}
\pndef{e14d/finetune-cifar100-10t-keep/uniform/shared/adam0-vs-adaml21e-4/probe/diff}{$+$0.5}
\pndef{e14d/finetune-cifar100-10t-keep/uniform/shared/adam0-vs-adaml21e-4/probe/hw}{0.8}
\pndef{e14d/finetune-cifar100-10t-keep/uniform/shared/adam0-vs-adaml21e-4/probe/n}{3}
\pndef{e14d/finetune-cifar100-10t-keep/uniform/shared/adam0-vs-adaml21e-4/probe/p}{0.126}
\pndef{e14d/finetune-cifar100-10t-keep/uniform/shared/adam0-vs-adaml21e-4/probe/wins}{3/3}
\pndef{e14d/finetune-cifar100-10t-keep/uniform/shared/adam0-vs-adamw0.05/acc/ci}{[$-$1.5, $+$1.7]}
\pndef{e14d/finetune-cifar100-10t-keep/uniform/shared/adam0-vs-adamw0.05/acc/diff}{$+$0.1}
\pndef{e14d/finetune-cifar100-10t-keep/uniform/shared/adam0-vs-adamw0.05/acc/hw}{1.6}
\pndef{e14d/finetune-cifar100-10t-keep/uniform/shared/adam0-vs-adamw0.05/acc/n}{3}
\pndef{e14d/finetune-cifar100-10t-keep/uniform/shared/adam0-vs-adamw0.05/acc/p}{0.787}
\pndef{e14d/finetune-cifar100-10t-keep/uniform/shared/adam0-vs-adamw0.05/acc/wins}{2/3}
\pndef{e14d/finetune-cifar100-10t-keep/uniform/shared/adam0-vs-adamw0.05/probe/ci}{[$-$0.2, $+$0.4]}
\pndef{e14d/finetune-cifar100-10t-keep/uniform/shared/adam0-vs-adamw0.05/probe/diff}{$+$0.1}
\pndef{e14d/finetune-cifar100-10t-keep/uniform/shared/adam0-vs-adamw0.05/probe/hw}{0.3}
\pndef{e14d/finetune-cifar100-10t-keep/uniform/shared/adam0-vs-adamw0.05/probe/n}{3}
\pndef{e14d/finetune-cifar100-10t-keep/uniform/shared/adam0-vs-adamw0.05/probe/p}{0.289}
\pndef{e14d/finetune-cifar100-10t-keep/uniform/shared/adam0-vs-adamw0.05/probe/wins}{2/3}
\pndef{e14d/finetune-cifar100-10t-keep/uniform/shared/adaml21e-4-vs-adam0/acc/ci}{[$-$5.1, $+$1.4]}
\pndef{e14d/finetune-cifar100-10t-keep/uniform/shared/adaml21e-4-vs-adam0/acc/diff}{$-$1.8}
\pndef{e14d/finetune-cifar100-10t-keep/uniform/shared/adaml21e-4-vs-adam0/acc/hw}{3.3}
\pndef{e14d/finetune-cifar100-10t-keep/uniform/shared/adaml21e-4-vs-adam0/acc/n}{3}
\pndef{e14d/finetune-cifar100-10t-keep/uniform/shared/adaml21e-4-vs-adam0/acc/p}{0.138}
\pndef{e14d/finetune-cifar100-10t-keep/uniform/shared/adaml21e-4-vs-adam0/acc/wins}{0/3}
\pndef{e14d/finetune-cifar100-10t-keep/uniform/shared/adaml21e-4-vs-adam0/probe/ci}{[$-$1.2, $+$0.3]}
\pndef{e14d/finetune-cifar100-10t-keep/uniform/shared/adaml21e-4-vs-adam0/probe/diff}{$-$0.5}
\pndef{e14d/finetune-cifar100-10t-keep/uniform/shared/adaml21e-4-vs-adam0/probe/hw}{0.8}
\pndef{e14d/finetune-cifar100-10t-keep/uniform/shared/adaml21e-4-vs-adam0/probe/n}{3}
\pndef{e14d/finetune-cifar100-10t-keep/uniform/shared/adaml21e-4-vs-adam0/probe/p}{0.126}
\pndef{e14d/finetune-cifar100-10t-keep/uniform/shared/adaml21e-4-vs-adam0/probe/wins}{0/3}
\pndef{e14d/finetune-cifar100-10t-keep/uniform/shared/adaml21e-4-vs-adamw0.05/acc/ci}{[$-$4.4, $+$1.0]}
\pndef{e14d/finetune-cifar100-10t-keep/uniform/shared/adaml21e-4-vs-adamw0.05/acc/diff}{$-$1.7}
\pndef{e14d/finetune-cifar100-10t-keep/uniform/shared/adaml21e-4-vs-adamw0.05/acc/hw}{2.7}
\pndef{e14d/finetune-cifar100-10t-keep/uniform/shared/adaml21e-4-vs-adamw0.05/acc/n}{3}
\pndef{e14d/finetune-cifar100-10t-keep/uniform/shared/adaml21e-4-vs-adamw0.05/acc/p}{0.112}
\pndef{e14d/finetune-cifar100-10t-keep/uniform/shared/adaml21e-4-vs-adamw0.05/acc/wins}{0/3}
\pndef{e14d/finetune-cifar100-10t-keep/uniform/shared/adaml21e-4-vs-adamw0.05/probe/ci}{[$-$0.9, $+$0.1]}
\pndef{e14d/finetune-cifar100-10t-keep/uniform/shared/adaml21e-4-vs-adamw0.05/probe/diff}{$-$0.4}
\pndef{e14d/finetune-cifar100-10t-keep/uniform/shared/adaml21e-4-vs-adamw0.05/probe/hw}{0.5}
\pndef{e14d/finetune-cifar100-10t-keep/uniform/shared/adaml21e-4-vs-adamw0.05/probe/n}{3}
\pndef{e14d/finetune-cifar100-10t-keep/uniform/shared/adaml21e-4-vs-adamw0.05/probe/p}{0.086}
\pndef{e14d/finetune-cifar100-10t-keep/uniform/shared/adaml21e-4-vs-adamw0.05/probe/wins}{0/3}
\pndef{e14d/finetune-cifar100-10t-keep/uniform/shared/adamw0.05-vs-adam0/acc/ci}{[$-$1.7, $+$1.5]}
\pndef{e14d/finetune-cifar100-10t-keep/uniform/shared/adamw0.05-vs-adam0/acc/diff}{$-$0.1}
\pndef{e14d/finetune-cifar100-10t-keep/uniform/shared/adamw0.05-vs-adam0/acc/hw}{1.6}
\pndef{e14d/finetune-cifar100-10t-keep/uniform/shared/adamw0.05-vs-adam0/acc/n}{3}
\pndef{e14d/finetune-cifar100-10t-keep/uniform/shared/adamw0.05-vs-adam0/acc/p}{0.787}
\pndef{e14d/finetune-cifar100-10t-keep/uniform/shared/adamw0.05-vs-adam0/acc/wins}{1/3}
\pndef{e14d/finetune-cifar100-10t-keep/uniform/shared/adamw0.05-vs-adam0/probe/ci}{[$-$0.4, $+$0.2]}
\pndef{e14d/finetune-cifar100-10t-keep/uniform/shared/adamw0.05-vs-adam0/probe/diff}{$-$0.1}
\pndef{e14d/finetune-cifar100-10t-keep/uniform/shared/adamw0.05-vs-adam0/probe/hw}{0.3}
\pndef{e14d/finetune-cifar100-10t-keep/uniform/shared/adamw0.05-vs-adam0/probe/n}{3}
\pndef{e14d/finetune-cifar100-10t-keep/uniform/shared/adamw0.05-vs-adam0/probe/p}{0.289}
\pndef{e14d/finetune-cifar100-10t-keep/uniform/shared/adamw0.05-vs-adam0/probe/wins}{1/3}
\pndef{e14d/finetune-cifar100-10t-keep/uniform/shared/adamw0.05-vs-adaml21e-4/acc/ci}{[$-$1.0, $+$4.4]}
\pndef{e14d/finetune-cifar100-10t-keep/uniform/shared/adamw0.05-vs-adaml21e-4/acc/diff}{$+$1.7}
\pndef{e14d/finetune-cifar100-10t-keep/uniform/shared/adamw0.05-vs-adaml21e-4/acc/hw}{2.7}
\pndef{e14d/finetune-cifar100-10t-keep/uniform/shared/adamw0.05-vs-adaml21e-4/acc/n}{3}
\pndef{e14d/finetune-cifar100-10t-keep/uniform/shared/adamw0.05-vs-adaml21e-4/acc/p}{0.112}
\pndef{e14d/finetune-cifar100-10t-keep/uniform/shared/adamw0.05-vs-adaml21e-4/acc/wins}{3/3}
\pndef{e14d/finetune-cifar100-10t-keep/uniform/shared/adamw0.05-vs-adaml21e-4/probe/ci}{[$-$0.1, $+$0.9]}
\pndef{e14d/finetune-cifar100-10t-keep/uniform/shared/adamw0.05-vs-adaml21e-4/probe/diff}{$+$0.4}
\pndef{e14d/finetune-cifar100-10t-keep/uniform/shared/adamw0.05-vs-adaml21e-4/probe/hw}{0.5}
\pndef{e14d/finetune-cifar100-10t-keep/uniform/shared/adamw0.05-vs-adaml21e-4/probe/n}{3}
\pndef{e14d/finetune-cifar100-10t-keep/uniform/shared/adamw0.05-vs-adaml21e-4/probe/p}{0.086}
\pndef{e14d/finetune-cifar100-10t-keep/uniform/shared/adamw0.05-vs-adaml21e-4/probe/wins}{3/3}
\pndef{e14d/finetune-cifar100-10t/er/shared/adam0-vs-adaml21e-4/acc/ci}{[$+$2.9, $+$3.8]}
\pndef{e14d/finetune-cifar100-10t/er/shared/adam0-vs-adaml21e-4/acc/diff}{$+$3.3}
\pndef{e14d/finetune-cifar100-10t/er/shared/adam0-vs-adaml21e-4/acc/hw}{0.5}
\pndef{e14d/finetune-cifar100-10t/er/shared/adam0-vs-adaml21e-4/acc/n}{5}
\pndef{e14d/finetune-cifar100-10t/er/shared/adam0-vs-adaml21e-4/acc/p}{$<$0.001}
\pndef{e14d/finetune-cifar100-10t/er/shared/adam0-vs-adaml21e-4/acc/wins}{5/5}
\pndef{e14d/finetune-cifar100-10t/er/shared/adam0-vs-adaml21e-4/probe/ci}{[$+$1.2, $+$2.1]}
\pndef{e14d/finetune-cifar100-10t/er/shared/adam0-vs-adaml21e-4/probe/diff}{$+$1.7}
\pndef{e14d/finetune-cifar100-10t/er/shared/adam0-vs-adaml21e-4/probe/hw}{0.4}
\pndef{e14d/finetune-cifar100-10t/er/shared/adam0-vs-adaml21e-4/probe/n}{5}
\pndef{e14d/finetune-cifar100-10t/er/shared/adam0-vs-adaml21e-4/probe/p}{$<$0.001}
\pndef{e14d/finetune-cifar100-10t/er/shared/adam0-vs-adaml21e-4/probe/wins}{5/5}
\pndef{e14d/finetune-cifar100-10t/er/shared/adam0-vs-adamw0.05/acc/ci}{[$-$0.3, $+$0.6]}
\pndef{e14d/finetune-cifar100-10t/er/shared/adam0-vs-adamw0.05/acc/diff}{$+$0.2}
\pndef{e14d/finetune-cifar100-10t/er/shared/adam0-vs-adamw0.05/acc/hw}{0.4}
\pndef{e14d/finetune-cifar100-10t/er/shared/adam0-vs-adamw0.05/acc/n}{5}
\pndef{e14d/finetune-cifar100-10t/er/shared/adam0-vs-adamw0.05/acc/p}{0.320}
\pndef{e14d/finetune-cifar100-10t/er/shared/adam0-vs-adamw0.05/acc/wins}{3/5}
\pndef{e14d/finetune-cifar100-10t/er/shared/adam0-vs-adamw0.05/probe/ci}{[$-$0.2, $+$0.2]}
\pndef{e14d/finetune-cifar100-10t/er/shared/adam0-vs-adamw0.05/probe/diff}{0.0}
\pndef{e14d/finetune-cifar100-10t/er/shared/adam0-vs-adamw0.05/probe/hw}{0.2}
\pndef{e14d/finetune-cifar100-10t/er/shared/adam0-vs-adamw0.05/probe/n}{5}
\pndef{e14d/finetune-cifar100-10t/er/shared/adam0-vs-adamw0.05/probe/p}{0.944}
\pndef{e14d/finetune-cifar100-10t/er/shared/adam0-vs-adamw0.05/probe/wins}{3/5}
\pndef{e14d/finetune-cifar100-10t/er/shared/adaml21e-4-vs-adam0/acc/ci}{[$-$3.8, $-$2.9]}
\pndef{e14d/finetune-cifar100-10t/er/shared/adaml21e-4-vs-adam0/acc/diff}{$-$3.3}
\pndef{e14d/finetune-cifar100-10t/er/shared/adaml21e-4-vs-adam0/acc/hw}{0.5}
\pndef{e14d/finetune-cifar100-10t/er/shared/adaml21e-4-vs-adam0/acc/n}{5}
\pndef{e14d/finetune-cifar100-10t/er/shared/adaml21e-4-vs-adam0/acc/p}{$<$0.001}
\pndef{e14d/finetune-cifar100-10t/er/shared/adaml21e-4-vs-adam0/acc/wins}{0/5}
\pndef{e14d/finetune-cifar100-10t/er/shared/adaml21e-4-vs-adam0/probe/ci}{[$-$2.1, $-$1.2]}
\pndef{e14d/finetune-cifar100-10t/er/shared/adaml21e-4-vs-adam0/probe/diff}{$-$1.7}
\pndef{e14d/finetune-cifar100-10t/er/shared/adaml21e-4-vs-adam0/probe/hw}{0.4}
\pndef{e14d/finetune-cifar100-10t/er/shared/adaml21e-4-vs-adam0/probe/n}{5}
\pndef{e14d/finetune-cifar100-10t/er/shared/adaml21e-4-vs-adam0/probe/p}{$<$0.001}
\pndef{e14d/finetune-cifar100-10t/er/shared/adaml21e-4-vs-adam0/probe/wins}{0/5}
\pndef{e14d/finetune-cifar100-10t/er/shared/adaml21e-4-vs-adamw0.05/acc/ci}{[$-$3.6, $-$2.7]}
\pndef{e14d/finetune-cifar100-10t/er/shared/adaml21e-4-vs-adamw0.05/acc/diff}{$-$3.1}
\pndef{e14d/finetune-cifar100-10t/er/shared/adaml21e-4-vs-adamw0.05/acc/hw}{0.5}
\pndef{e14d/finetune-cifar100-10t/er/shared/adaml21e-4-vs-adamw0.05/acc/n}{5}
\pndef{e14d/finetune-cifar100-10t/er/shared/adaml21e-4-vs-adamw0.05/acc/p}{$<$0.001}
\pndef{e14d/finetune-cifar100-10t/er/shared/adaml21e-4-vs-adamw0.05/acc/wins}{0/5}
\pndef{e14d/finetune-cifar100-10t/er/shared/adaml21e-4-vs-adamw0.05/probe/ci}{[$-$2.1, $-$1.2]}
\pndef{e14d/finetune-cifar100-10t/er/shared/adaml21e-4-vs-adamw0.05/probe/diff}{$-$1.7}
\pndef{e14d/finetune-cifar100-10t/er/shared/adaml21e-4-vs-adamw0.05/probe/hw}{0.4}
\pndef{e14d/finetune-cifar100-10t/er/shared/adaml21e-4-vs-adamw0.05/probe/n}{5}
\pndef{e14d/finetune-cifar100-10t/er/shared/adaml21e-4-vs-adamw0.05/probe/p}{$<$0.001}
\pndef{e14d/finetune-cifar100-10t/er/shared/adaml21e-4-vs-adamw0.05/probe/wins}{0/5}
\pndef{e14d/finetune-cifar100-10t/er/shared/adamw0.05-vs-adam0/acc/ci}{[$-$0.6, $+$0.3]}
\pndef{e14d/finetune-cifar100-10t/er/shared/adamw0.05-vs-adam0/acc/diff}{$-$0.2}
\pndef{e14d/finetune-cifar100-10t/er/shared/adamw0.05-vs-adam0/acc/hw}{0.4}
\pndef{e14d/finetune-cifar100-10t/er/shared/adamw0.05-vs-adam0/acc/n}{5}
\pndef{e14d/finetune-cifar100-10t/er/shared/adamw0.05-vs-adam0/acc/p}{0.320}
\pndef{e14d/finetune-cifar100-10t/er/shared/adamw0.05-vs-adam0/acc/wins}{2/5}
\pndef{e14d/finetune-cifar100-10t/er/shared/adamw0.05-vs-adam0/probe/ci}{[$-$0.2, $+$0.2]}
\pndef{e14d/finetune-cifar100-10t/er/shared/adamw0.05-vs-adam0/probe/diff}{0.0}
\pndef{e14d/finetune-cifar100-10t/er/shared/adamw0.05-vs-adam0/probe/hw}{0.2}
\pndef{e14d/finetune-cifar100-10t/er/shared/adamw0.05-vs-adam0/probe/n}{5}
\pndef{e14d/finetune-cifar100-10t/er/shared/adamw0.05-vs-adam0/probe/p}{0.944}
\pndef{e14d/finetune-cifar100-10t/er/shared/adamw0.05-vs-adam0/probe/wins}{2/5}
\pndef{e14d/finetune-cifar100-10t/er/shared/adamw0.05-vs-adaml21e-4/acc/ci}{[$+$2.7, $+$3.6]}
\pndef{e14d/finetune-cifar100-10t/er/shared/adamw0.05-vs-adaml21e-4/acc/diff}{$+$3.1}
\pndef{e14d/finetune-cifar100-10t/er/shared/adamw0.05-vs-adaml21e-4/acc/hw}{0.5}
\pndef{e14d/finetune-cifar100-10t/er/shared/adamw0.05-vs-adaml21e-4/acc/n}{5}
\pndef{e14d/finetune-cifar100-10t/er/shared/adamw0.05-vs-adaml21e-4/acc/p}{$<$0.001}
\pndef{e14d/finetune-cifar100-10t/er/shared/adamw0.05-vs-adaml21e-4/acc/wins}{5/5}
\pndef{e14d/finetune-cifar100-10t/er/shared/adamw0.05-vs-adaml21e-4/probe/ci}{[$+$1.2, $+$2.1]}
\pndef{e14d/finetune-cifar100-10t/er/shared/adamw0.05-vs-adaml21e-4/probe/diff}{$+$1.7}
\pndef{e14d/finetune-cifar100-10t/er/shared/adamw0.05-vs-adaml21e-4/probe/hw}{0.4}
\pndef{e14d/finetune-cifar100-10t/er/shared/adamw0.05-vs-adaml21e-4/probe/n}{5}
\pndef{e14d/finetune-cifar100-10t/er/shared/adamw0.05-vs-adaml21e-4/probe/p}{$<$0.001}
\pndef{e14d/finetune-cifar100-10t/er/shared/adamw0.05-vs-adaml21e-4/probe/wins}{5/5}
\pndef{e14d/finetune-cifar100-10t/uniform/shared/adam0-vs-adaml21e-4/acc/ci}{[$+$62.5, $+$65.6]}
\pndef{e14d/finetune-cifar100-10t/uniform/shared/adam0-vs-adaml21e-4/acc/diff}{$+$64.0}
\pndef{e14d/finetune-cifar100-10t/uniform/shared/adam0-vs-adaml21e-4/acc/hw}{1.5}
\pndef{e14d/finetune-cifar100-10t/uniform/shared/adam0-vs-adaml21e-4/acc/n}{5}
\pndef{e14d/finetune-cifar100-10t/uniform/shared/adam0-vs-adaml21e-4/acc/p}{$<$0.001}
\pndef{e14d/finetune-cifar100-10t/uniform/shared/adam0-vs-adaml21e-4/acc/wins}{5/5}
\pndef{e14d/finetune-cifar100-10t/uniform/shared/adam0-vs-adaml21e-4/probe/ci}{[$+$3.6, $+$4.3]}
\pndef{e14d/finetune-cifar100-10t/uniform/shared/adam0-vs-adaml21e-4/probe/diff}{$+$4.0}
\pndef{e14d/finetune-cifar100-10t/uniform/shared/adam0-vs-adaml21e-4/probe/hw}{0.3}
\pndef{e14d/finetune-cifar100-10t/uniform/shared/adam0-vs-adaml21e-4/probe/n}{5}
\pndef{e14d/finetune-cifar100-10t/uniform/shared/adam0-vs-adaml21e-4/probe/p}{$<$0.001}
\pndef{e14d/finetune-cifar100-10t/uniform/shared/adam0-vs-adaml21e-4/probe/wins}{5/5}
\pndef{e14d/finetune-cifar100-10t/uniform/shared/adam0-vs-adamw0.05/acc/ci}{[$-$1.0, $+$2.1]}
\pndef{e14d/finetune-cifar100-10t/uniform/shared/adam0-vs-adamw0.05/acc/diff}{$+$0.5}
\pndef{e14d/finetune-cifar100-10t/uniform/shared/adam0-vs-adamw0.05/acc/hw}{1.6}
\pndef{e14d/finetune-cifar100-10t/uniform/shared/adam0-vs-adamw0.05/acc/n}{5}
\pndef{e14d/finetune-cifar100-10t/uniform/shared/adam0-vs-adamw0.05/acc/p}{0.410}
\pndef{e14d/finetune-cifar100-10t/uniform/shared/adam0-vs-adamw0.05/acc/wins}{4/5}
\pndef{e14d/finetune-cifar100-10t/uniform/shared/adam0-vs-adamw0.05/probe/ci}{[$-$0.3, $+$0.3]}
\pndef{e14d/finetune-cifar100-10t/uniform/shared/adam0-vs-adamw0.05/probe/diff}{0.0}
\pndef{e14d/finetune-cifar100-10t/uniform/shared/adam0-vs-adamw0.05/probe/hw}{0.3}
\pndef{e14d/finetune-cifar100-10t/uniform/shared/adam0-vs-adamw0.05/probe/n}{5}
\pndef{e14d/finetune-cifar100-10t/uniform/shared/adam0-vs-adamw0.05/probe/p}{0.930}
\pndef{e14d/finetune-cifar100-10t/uniform/shared/adam0-vs-adamw0.05/probe/wins}{4/5}
\pndef{e14d/finetune-cifar100-10t/uniform/shared/adaml21e-4-vs-adam0/acc/ci}{[$-$65.6, $-$62.5]}
\pndef{e14d/finetune-cifar100-10t/uniform/shared/adaml21e-4-vs-adam0/acc/diff}{$-$64.0}
\pndef{e14d/finetune-cifar100-10t/uniform/shared/adaml21e-4-vs-adam0/acc/hw}{1.5}
\pndef{e14d/finetune-cifar100-10t/uniform/shared/adaml21e-4-vs-adam0/acc/n}{5}
\pndef{e14d/finetune-cifar100-10t/uniform/shared/adaml21e-4-vs-adam0/acc/p}{$<$0.001}
\pndef{e14d/finetune-cifar100-10t/uniform/shared/adaml21e-4-vs-adam0/acc/wins}{0/5}
\pndef{e14d/finetune-cifar100-10t/uniform/shared/adaml21e-4-vs-adam0/probe/ci}{[$-$4.3, $-$3.6]}
\pndef{e14d/finetune-cifar100-10t/uniform/shared/adaml21e-4-vs-adam0/probe/diff}{$-$4.0}
\pndef{e14d/finetune-cifar100-10t/uniform/shared/adaml21e-4-vs-adam0/probe/hw}{0.3}
\pndef{e14d/finetune-cifar100-10t/uniform/shared/adaml21e-4-vs-adam0/probe/n}{5}
\pndef{e14d/finetune-cifar100-10t/uniform/shared/adaml21e-4-vs-adam0/probe/p}{$<$0.001}
\pndef{e14d/finetune-cifar100-10t/uniform/shared/adaml21e-4-vs-adam0/probe/wins}{0/5}
\pndef{e14d/finetune-cifar100-10t/uniform/shared/adaml21e-4-vs-adamw0.05/acc/ci}{[$-$64.8, $-$62.3]}
\pndef{e14d/finetune-cifar100-10t/uniform/shared/adaml21e-4-vs-adamw0.05/acc/diff}{$-$63.5}
\pndef{e14d/finetune-cifar100-10t/uniform/shared/adaml21e-4-vs-adamw0.05/acc/hw}{1.3}
\pndef{e14d/finetune-cifar100-10t/uniform/shared/adaml21e-4-vs-adamw0.05/acc/n}{5}
\pndef{e14d/finetune-cifar100-10t/uniform/shared/adaml21e-4-vs-adamw0.05/acc/p}{$<$0.001}
\pndef{e14d/finetune-cifar100-10t/uniform/shared/adaml21e-4-vs-adamw0.05/acc/wins}{0/5}
\pndef{e14d/finetune-cifar100-10t/uniform/shared/adaml21e-4-vs-adamw0.05/probe/ci}{[$-$4.3, $-$3.6]}
\pndef{e14d/finetune-cifar100-10t/uniform/shared/adaml21e-4-vs-adamw0.05/probe/diff}{$-$3.9}
\pndef{e14d/finetune-cifar100-10t/uniform/shared/adaml21e-4-vs-adamw0.05/probe/hw}{0.4}
\pndef{e14d/finetune-cifar100-10t/uniform/shared/adaml21e-4-vs-adamw0.05/probe/n}{5}
\pndef{e14d/finetune-cifar100-10t/uniform/shared/adaml21e-4-vs-adamw0.05/probe/p}{$<$0.001}
\pndef{e14d/finetune-cifar100-10t/uniform/shared/adaml21e-4-vs-adamw0.05/probe/wins}{0/5}
\pndef{e14d/finetune-cifar100-10t/uniform/shared/adamw0.05-vs-adam0/acc/ci}{[$-$2.1, $+$1.0]}
\pndef{e14d/finetune-cifar100-10t/uniform/shared/adamw0.05-vs-adam0/acc/diff}{$-$0.5}
\pndef{e14d/finetune-cifar100-10t/uniform/shared/adamw0.05-vs-adam0/acc/hw}{1.6}
\pndef{e14d/finetune-cifar100-10t/uniform/shared/adamw0.05-vs-adam0/acc/n}{5}
\pndef{e14d/finetune-cifar100-10t/uniform/shared/adamw0.05-vs-adam0/acc/p}{0.410}
\pndef{e14d/finetune-cifar100-10t/uniform/shared/adamw0.05-vs-adam0/acc/wins}{1/5}
\pndef{e14d/finetune-cifar100-10t/uniform/shared/adamw0.05-vs-adam0/probe/ci}{[$-$0.3, $+$0.3]}
\pndef{e14d/finetune-cifar100-10t/uniform/shared/adamw0.05-vs-adam0/probe/diff}{0.0}
\pndef{e14d/finetune-cifar100-10t/uniform/shared/adamw0.05-vs-adam0/probe/hw}{0.3}
\pndef{e14d/finetune-cifar100-10t/uniform/shared/adamw0.05-vs-adam0/probe/n}{5}
\pndef{e14d/finetune-cifar100-10t/uniform/shared/adamw0.05-vs-adam0/probe/p}{0.930}
\pndef{e14d/finetune-cifar100-10t/uniform/shared/adamw0.05-vs-adam0/probe/wins}{1/5}
\pndef{e14d/finetune-cifar100-10t/uniform/shared/adamw0.05-vs-adaml21e-4/acc/ci}{[$+$62.3, $+$64.8]}
\pndef{e14d/finetune-cifar100-10t/uniform/shared/adamw0.05-vs-adaml21e-4/acc/diff}{$+$63.5}
\pndef{e14d/finetune-cifar100-10t/uniform/shared/adamw0.05-vs-adaml21e-4/acc/hw}{1.3}
\pndef{e14d/finetune-cifar100-10t/uniform/shared/adamw0.05-vs-adaml21e-4/acc/n}{5}
\pndef{e14d/finetune-cifar100-10t/uniform/shared/adamw0.05-vs-adaml21e-4/acc/p}{$<$0.001}
\pndef{e14d/finetune-cifar100-10t/uniform/shared/adamw0.05-vs-adaml21e-4/acc/wins}{5/5}
\pndef{e14d/finetune-cifar100-10t/uniform/shared/adamw0.05-vs-adaml21e-4/probe/ci}{[$+$3.6, $+$4.3]}
\pndef{e14d/finetune-cifar100-10t/uniform/shared/adamw0.05-vs-adaml21e-4/probe/diff}{$+$3.9}
\pndef{e14d/finetune-cifar100-10t/uniform/shared/adamw0.05-vs-adaml21e-4/probe/hw}{0.4}
\pndef{e14d/finetune-cifar100-10t/uniform/shared/adamw0.05-vs-adaml21e-4/probe/n}{5}
\pndef{e14d/finetune-cifar100-10t/uniform/shared/adamw0.05-vs-adaml21e-4/probe/p}{$<$0.001}
\pndef{e14d/finetune-cifar100-10t/uniform/shared/adamw0.05-vs-adaml21e-4/probe/wins}{5/5}
\pndef{e14d/frozen-cifar100-10t-cil/er/shared/adam0-vs-adaml21e-4/acc/ci}{[$-$0.5, $-$0.3]}
\pndef{e14d/frozen-cifar100-10t-cil/er/shared/adam0-vs-adaml21e-4/acc/diff}{$-$0.4}
\pndef{e14d/frozen-cifar100-10t-cil/er/shared/adam0-vs-adaml21e-4/acc/hw}{0.1}
\pndef{e14d/frozen-cifar100-10t-cil/er/shared/adam0-vs-adaml21e-4/acc/n}{10}
\pndef{e14d/frozen-cifar100-10t-cil/er/shared/adam0-vs-adaml21e-4/acc/p}{$<$0.001}
\pndef{e14d/frozen-cifar100-10t-cil/er/shared/adam0-vs-adaml21e-4/acc/wins}{0/10}
\pndef{e14d/frozen-cifar100-10t-cil/er/shared/adam0-vs-adaml21e-4/probe/ci}{[0.0, 0.0]}
\pndef{e14d/frozen-cifar100-10t-cil/er/shared/adam0-vs-adaml21e-4/probe/diff}{0.0}
\pndef{e14d/frozen-cifar100-10t-cil/er/shared/adam0-vs-adaml21e-4/probe/hw}{0.0}
\pndef{e14d/frozen-cifar100-10t-cil/er/shared/adam0-vs-adaml21e-4/probe/n}{10}
\pndef{e14d/frozen-cifar100-10t-cil/er/shared/adam0-vs-adaml21e-4/probe/p}{--}
\pndef{e14d/frozen-cifar100-10t-cil/er/shared/adam0-vs-adaml21e-4/probe/wins}{0/10}
\pndef{e14d/frozen-cifar100-10t-cil/er/shared/adam0-vs-adamw0.05/acc/ci}{[$-$0.1, 0.0]}
\pndef{e14d/frozen-cifar100-10t-cil/er/shared/adam0-vs-adamw0.05/acc/diff}{0.0}
\pndef{e14d/frozen-cifar100-10t-cil/er/shared/adam0-vs-adamw0.05/acc/hw}{0.0}
\pndef{e14d/frozen-cifar100-10t-cil/er/shared/adam0-vs-adamw0.05/acc/n}{10}
\pndef{e14d/frozen-cifar100-10t-cil/er/shared/adam0-vs-adamw0.05/acc/p}{0.123}
\pndef{e14d/frozen-cifar100-10t-cil/er/shared/adam0-vs-adamw0.05/acc/wins}{3/10}
\pndef{e14d/frozen-cifar100-10t-cil/er/shared/adam0-vs-adamw0.05/probe/ci}{[0.0, 0.0]}
\pndef{e14d/frozen-cifar100-10t-cil/er/shared/adam0-vs-adamw0.05/probe/diff}{0.0}
\pndef{e14d/frozen-cifar100-10t-cil/er/shared/adam0-vs-adamw0.05/probe/hw}{0.0}
\pndef{e14d/frozen-cifar100-10t-cil/er/shared/adam0-vs-adamw0.05/probe/n}{10}
\pndef{e14d/frozen-cifar100-10t-cil/er/shared/adam0-vs-adamw0.05/probe/p}{--}
\pndef{e14d/frozen-cifar100-10t-cil/er/shared/adam0-vs-adamw0.05/probe/wins}{0/10}
\pndef{e14d/frozen-cifar100-10t-cil/er/shared/adaml21e-4-vs-adam0/acc/ci}{[$+$0.3, $+$0.5]}
\pndef{e14d/frozen-cifar100-10t-cil/er/shared/adaml21e-4-vs-adam0/acc/diff}{$+$0.4}
\pndef{e14d/frozen-cifar100-10t-cil/er/shared/adaml21e-4-vs-adam0/acc/hw}{0.1}
\pndef{e14d/frozen-cifar100-10t-cil/er/shared/adaml21e-4-vs-adam0/acc/n}{10}
\pndef{e14d/frozen-cifar100-10t-cil/er/shared/adaml21e-4-vs-adam0/acc/p}{$<$0.001}
\pndef{e14d/frozen-cifar100-10t-cil/er/shared/adaml21e-4-vs-adam0/acc/wins}{10/10}
\pndef{e14d/frozen-cifar100-10t-cil/er/shared/adaml21e-4-vs-adam0/probe/ci}{[0.0, 0.0]}
\pndef{e14d/frozen-cifar100-10t-cil/er/shared/adaml21e-4-vs-adam0/probe/diff}{0.0}
\pndef{e14d/frozen-cifar100-10t-cil/er/shared/adaml21e-4-vs-adam0/probe/hw}{0.0}
\pndef{e14d/frozen-cifar100-10t-cil/er/shared/adaml21e-4-vs-adam0/probe/n}{10}
\pndef{e14d/frozen-cifar100-10t-cil/er/shared/adaml21e-4-vs-adam0/probe/p}{--}
\pndef{e14d/frozen-cifar100-10t-cil/er/shared/adaml21e-4-vs-adam0/probe/wins}{0/10}
\pndef{e14d/frozen-cifar100-10t-cil/er/shared/adaml21e-4-vs-adamw0.05/acc/ci}{[$+$0.2, $+$0.4]}
\pndef{e14d/frozen-cifar100-10t-cil/er/shared/adaml21e-4-vs-adamw0.05/acc/diff}{$+$0.3}
\pndef{e14d/frozen-cifar100-10t-cil/er/shared/adaml21e-4-vs-adamw0.05/acc/hw}{0.1}
\pndef{e14d/frozen-cifar100-10t-cil/er/shared/adaml21e-4-vs-adamw0.05/acc/n}{10}
\pndef{e14d/frozen-cifar100-10t-cil/er/shared/adaml21e-4-vs-adamw0.05/acc/p}{$<$0.001}
\pndef{e14d/frozen-cifar100-10t-cil/er/shared/adaml21e-4-vs-adamw0.05/acc/wins}{9/10}
\pndef{e14d/frozen-cifar100-10t-cil/er/shared/adaml21e-4-vs-adamw0.05/probe/ci}{[0.0, 0.0]}
\pndef{e14d/frozen-cifar100-10t-cil/er/shared/adaml21e-4-vs-adamw0.05/probe/diff}{0.0}
\pndef{e14d/frozen-cifar100-10t-cil/er/shared/adaml21e-4-vs-adamw0.05/probe/hw}{0.0}
\pndef{e14d/frozen-cifar100-10t-cil/er/shared/adaml21e-4-vs-adamw0.05/probe/n}{10}
\pndef{e14d/frozen-cifar100-10t-cil/er/shared/adaml21e-4-vs-adamw0.05/probe/p}{--}
\pndef{e14d/frozen-cifar100-10t-cil/er/shared/adaml21e-4-vs-adamw0.05/probe/wins}{0/10}
\pndef{e14d/frozen-cifar100-10t-cil/er/shared/adamw0.05-vs-adam0/acc/ci}{[0.0, $+$0.1]}
\pndef{e14d/frozen-cifar100-10t-cil/er/shared/adamw0.05-vs-adam0/acc/diff}{0.0}
\pndef{e14d/frozen-cifar100-10t-cil/er/shared/adamw0.05-vs-adam0/acc/hw}{0.0}
\pndef{e14d/frozen-cifar100-10t-cil/er/shared/adamw0.05-vs-adam0/acc/n}{10}
\pndef{e14d/frozen-cifar100-10t-cil/er/shared/adamw0.05-vs-adam0/acc/p}{0.123}
\pndef{e14d/frozen-cifar100-10t-cil/er/shared/adamw0.05-vs-adam0/acc/wins}{7/10}
\pndef{e14d/frozen-cifar100-10t-cil/er/shared/adamw0.05-vs-adam0/probe/ci}{[0.0, 0.0]}
\pndef{e14d/frozen-cifar100-10t-cil/er/shared/adamw0.05-vs-adam0/probe/diff}{0.0}
\pndef{e14d/frozen-cifar100-10t-cil/er/shared/adamw0.05-vs-adam0/probe/hw}{0.0}
\pndef{e14d/frozen-cifar100-10t-cil/er/shared/adamw0.05-vs-adam0/probe/n}{10}
\pndef{e14d/frozen-cifar100-10t-cil/er/shared/adamw0.05-vs-adam0/probe/p}{--}
\pndef{e14d/frozen-cifar100-10t-cil/er/shared/adamw0.05-vs-adam0/probe/wins}{0/10}
\pndef{e14d/frozen-cifar100-10t-cil/er/shared/adamw0.05-vs-adaml21e-4/acc/ci}{[$-$0.4, $-$0.2]}
\pndef{e14d/frozen-cifar100-10t-cil/er/shared/adamw0.05-vs-adaml21e-4/acc/diff}{$-$0.3}
\pndef{e14d/frozen-cifar100-10t-cil/er/shared/adamw0.05-vs-adaml21e-4/acc/hw}{0.1}
\pndef{e14d/frozen-cifar100-10t-cil/er/shared/adamw0.05-vs-adaml21e-4/acc/n}{10}
\pndef{e14d/frozen-cifar100-10t-cil/er/shared/adamw0.05-vs-adaml21e-4/acc/p}{$<$0.001}
\pndef{e14d/frozen-cifar100-10t-cil/er/shared/adamw0.05-vs-adaml21e-4/acc/wins}{1/10}
\pndef{e14d/frozen-cifar100-10t-cil/er/shared/adamw0.05-vs-adaml21e-4/probe/ci}{[0.0, 0.0]}
\pndef{e14d/frozen-cifar100-10t-cil/er/shared/adamw0.05-vs-adaml21e-4/probe/diff}{0.0}
\pndef{e14d/frozen-cifar100-10t-cil/er/shared/adamw0.05-vs-adaml21e-4/probe/hw}{0.0}
\pndef{e14d/frozen-cifar100-10t-cil/er/shared/adamw0.05-vs-adaml21e-4/probe/n}{10}
\pndef{e14d/frozen-cifar100-10t-cil/er/shared/adamw0.05-vs-adaml21e-4/probe/p}{--}
\pndef{e14d/frozen-cifar100-10t-cil/er/shared/adamw0.05-vs-adaml21e-4/probe/wins}{0/10}
\pndef{e14d/frozen-cifar100-10t-cil/er/shared_reinit/adam0-vs-adaml21e-4/acc/ci}{[$-$0.1, 0.0]}
\pndef{e14d/frozen-cifar100-10t-cil/er/shared_reinit/adam0-vs-adaml21e-4/acc/diff}{0.0}
\pndef{e14d/frozen-cifar100-10t-cil/er/shared_reinit/adam0-vs-adaml21e-4/acc/hw}{0.0}
\pndef{e14d/frozen-cifar100-10t-cil/er/shared_reinit/adam0-vs-adaml21e-4/acc/n}{10}
\pndef{e14d/frozen-cifar100-10t-cil/er/shared_reinit/adam0-vs-adaml21e-4/acc/p}{$<$0.001}
\pndef{e14d/frozen-cifar100-10t-cil/er/shared_reinit/adam0-vs-adaml21e-4/acc/wins}{0/10}
\pndef{e14d/frozen-cifar100-10t-cil/er/shared_reinit/adam0-vs-adaml21e-4/probe/ci}{[0.0, 0.0]}
\pndef{e14d/frozen-cifar100-10t-cil/er/shared_reinit/adam0-vs-adaml21e-4/probe/diff}{0.0}
\pndef{e14d/frozen-cifar100-10t-cil/er/shared_reinit/adam0-vs-adaml21e-4/probe/hw}{0.0}
\pndef{e14d/frozen-cifar100-10t-cil/er/shared_reinit/adam0-vs-adaml21e-4/probe/n}{10}
\pndef{e14d/frozen-cifar100-10t-cil/er/shared_reinit/adam0-vs-adaml21e-4/probe/p}{--}
\pndef{e14d/frozen-cifar100-10t-cil/er/shared_reinit/adam0-vs-adaml21e-4/probe/wins}{0/10}
\pndef{e14d/frozen-cifar100-10t-cil/er/shared_reinit/adam0-vs-adamw0.05/acc/ci}{[$-$0.1, 0.0]}
\pndef{e14d/frozen-cifar100-10t-cil/er/shared_reinit/adam0-vs-adamw0.05/acc/diff}{0.0}
\pndef{e14d/frozen-cifar100-10t-cil/er/shared_reinit/adam0-vs-adamw0.05/acc/hw}{0.0}
\pndef{e14d/frozen-cifar100-10t-cil/er/shared_reinit/adam0-vs-adamw0.05/acc/n}{10}
\pndef{e14d/frozen-cifar100-10t-cil/er/shared_reinit/adam0-vs-adamw0.05/acc/p}{0.083}
\pndef{e14d/frozen-cifar100-10t-cil/er/shared_reinit/adam0-vs-adamw0.05/acc/wins}{3/10}
\pndef{e14d/frozen-cifar100-10t-cil/er/shared_reinit/adam0-vs-adamw0.05/probe/ci}{[0.0, 0.0]}
\pndef{e14d/frozen-cifar100-10t-cil/er/shared_reinit/adam0-vs-adamw0.05/probe/diff}{0.0}
\pndef{e14d/frozen-cifar100-10t-cil/er/shared_reinit/adam0-vs-adamw0.05/probe/hw}{0.0}
\pndef{e14d/frozen-cifar100-10t-cil/er/shared_reinit/adam0-vs-adamw0.05/probe/n}{10}
\pndef{e14d/frozen-cifar100-10t-cil/er/shared_reinit/adam0-vs-adamw0.05/probe/p}{--}
\pndef{e14d/frozen-cifar100-10t-cil/er/shared_reinit/adam0-vs-adamw0.05/probe/wins}{0/10}
\pndef{e14d/frozen-cifar100-10t-cil/er/shared_reinit/adaml21e-4-vs-adam0/acc/ci}{[0.0, $+$0.1]}
\pndef{e14d/frozen-cifar100-10t-cil/er/shared_reinit/adaml21e-4-vs-adam0/acc/diff}{0.0}
\pndef{e14d/frozen-cifar100-10t-cil/er/shared_reinit/adaml21e-4-vs-adam0/acc/hw}{0.0}
\pndef{e14d/frozen-cifar100-10t-cil/er/shared_reinit/adaml21e-4-vs-adam0/acc/n}{10}
\pndef{e14d/frozen-cifar100-10t-cil/er/shared_reinit/adaml21e-4-vs-adam0/acc/p}{$<$0.001}
\pndef{e14d/frozen-cifar100-10t-cil/er/shared_reinit/adaml21e-4-vs-adam0/acc/wins}{10/10}
\pndef{e14d/frozen-cifar100-10t-cil/er/shared_reinit/adaml21e-4-vs-adam0/probe/ci}{[0.0, 0.0]}
\pndef{e14d/frozen-cifar100-10t-cil/er/shared_reinit/adaml21e-4-vs-adam0/probe/diff}{0.0}
\pndef{e14d/frozen-cifar100-10t-cil/er/shared_reinit/adaml21e-4-vs-adam0/probe/hw}{0.0}
\pndef{e14d/frozen-cifar100-10t-cil/er/shared_reinit/adaml21e-4-vs-adam0/probe/n}{10}
\pndef{e14d/frozen-cifar100-10t-cil/er/shared_reinit/adaml21e-4-vs-adam0/probe/p}{--}
\pndef{e14d/frozen-cifar100-10t-cil/er/shared_reinit/adaml21e-4-vs-adam0/probe/wins}{0/10}
\pndef{e14d/frozen-cifar100-10t-cil/er/shared_reinit/adaml21e-4-vs-adamw0.05/acc/ci}{[0.0, 0.0]}
\pndef{e14d/frozen-cifar100-10t-cil/er/shared_reinit/adaml21e-4-vs-adamw0.05/acc/diff}{0.0}
\pndef{e14d/frozen-cifar100-10t-cil/er/shared_reinit/adaml21e-4-vs-adamw0.05/acc/hw}{0.0}
\pndef{e14d/frozen-cifar100-10t-cil/er/shared_reinit/adaml21e-4-vs-adamw0.05/acc/n}{10}
\pndef{e14d/frozen-cifar100-10t-cil/er/shared_reinit/adaml21e-4-vs-adamw0.05/acc/p}{0.352}
\pndef{e14d/frozen-cifar100-10t-cil/er/shared_reinit/adaml21e-4-vs-adamw0.05/acc/wins}{6/10}
\pndef{e14d/frozen-cifar100-10t-cil/er/shared_reinit/adaml21e-4-vs-adamw0.05/probe/ci}{[0.0, 0.0]}
\pndef{e14d/frozen-cifar100-10t-cil/er/shared_reinit/adaml21e-4-vs-adamw0.05/probe/diff}{0.0}
\pndef{e14d/frozen-cifar100-10t-cil/er/shared_reinit/adaml21e-4-vs-adamw0.05/probe/hw}{0.0}
\pndef{e14d/frozen-cifar100-10t-cil/er/shared_reinit/adaml21e-4-vs-adamw0.05/probe/n}{10}
\pndef{e14d/frozen-cifar100-10t-cil/er/shared_reinit/adaml21e-4-vs-adamw0.05/probe/p}{--}
\pndef{e14d/frozen-cifar100-10t-cil/er/shared_reinit/adaml21e-4-vs-adamw0.05/probe/wins}{0/10}
\pndef{e14d/frozen-cifar100-10t-cil/er/shared_reinit/adamw0.05-vs-adam0/acc/ci}{[0.0, $+$0.1]}
\pndef{e14d/frozen-cifar100-10t-cil/er/shared_reinit/adamw0.05-vs-adam0/acc/diff}{0.0}
\pndef{e14d/frozen-cifar100-10t-cil/er/shared_reinit/adamw0.05-vs-adam0/acc/hw}{0.0}
\pndef{e14d/frozen-cifar100-10t-cil/er/shared_reinit/adamw0.05-vs-adam0/acc/n}{10}
\pndef{e14d/frozen-cifar100-10t-cil/er/shared_reinit/adamw0.05-vs-adam0/acc/p}{0.083}
\pndef{e14d/frozen-cifar100-10t-cil/er/shared_reinit/adamw0.05-vs-adam0/acc/wins}{7/10}
\pndef{e14d/frozen-cifar100-10t-cil/er/shared_reinit/adamw0.05-vs-adam0/probe/ci}{[0.0, 0.0]}
\pndef{e14d/frozen-cifar100-10t-cil/er/shared_reinit/adamw0.05-vs-adam0/probe/diff}{0.0}
\pndef{e14d/frozen-cifar100-10t-cil/er/shared_reinit/adamw0.05-vs-adam0/probe/hw}{0.0}
\pndef{e14d/frozen-cifar100-10t-cil/er/shared_reinit/adamw0.05-vs-adam0/probe/n}{10}
\pndef{e14d/frozen-cifar100-10t-cil/er/shared_reinit/adamw0.05-vs-adam0/probe/p}{--}
\pndef{e14d/frozen-cifar100-10t-cil/er/shared_reinit/adamw0.05-vs-adam0/probe/wins}{0/10}
\pndef{e14d/frozen-cifar100-10t-cil/er/shared_reinit/adamw0.05-vs-adaml21e-4/acc/ci}{[0.0, 0.0]}
\pndef{e14d/frozen-cifar100-10t-cil/er/shared_reinit/adamw0.05-vs-adaml21e-4/acc/diff}{0.0}
\pndef{e14d/frozen-cifar100-10t-cil/er/shared_reinit/adamw0.05-vs-adaml21e-4/acc/hw}{0.0}
\pndef{e14d/frozen-cifar100-10t-cil/er/shared_reinit/adamw0.05-vs-adaml21e-4/acc/n}{10}
\pndef{e14d/frozen-cifar100-10t-cil/er/shared_reinit/adamw0.05-vs-adaml21e-4/acc/p}{0.352}
\pndef{e14d/frozen-cifar100-10t-cil/er/shared_reinit/adamw0.05-vs-adaml21e-4/acc/wins}{4/10}
\pndef{e14d/frozen-cifar100-10t-cil/er/shared_reinit/adamw0.05-vs-adaml21e-4/probe/ci}{[0.0, 0.0]}
\pndef{e14d/frozen-cifar100-10t-cil/er/shared_reinit/adamw0.05-vs-adaml21e-4/probe/diff}{0.0}
\pndef{e14d/frozen-cifar100-10t-cil/er/shared_reinit/adamw0.05-vs-adaml21e-4/probe/hw}{0.0}
\pndef{e14d/frozen-cifar100-10t-cil/er/shared_reinit/adamw0.05-vs-adaml21e-4/probe/n}{10}
\pndef{e14d/frozen-cifar100-10t-cil/er/shared_reinit/adamw0.05-vs-adaml21e-4/probe/p}{--}
\pndef{e14d/frozen-cifar100-10t-cil/er/shared_reinit/adamw0.05-vs-adaml21e-4/probe/wins}{0/10}
\pndef{e14d/frozen-cifar100-10t-cil/uniform/shared/adam0-vs-adaml21e-4/acc/ci}{[0.0, $+$0.3]}
\pndef{e14d/frozen-cifar100-10t-cil/uniform/shared/adam0-vs-adaml21e-4/acc/diff}{$+$0.1}
\pndef{e14d/frozen-cifar100-10t-cil/uniform/shared/adam0-vs-adaml21e-4/acc/hw}{0.1}
\pndef{e14d/frozen-cifar100-10t-cil/uniform/shared/adam0-vs-adaml21e-4/acc/n}{10}
\pndef{e14d/frozen-cifar100-10t-cil/uniform/shared/adam0-vs-adaml21e-4/acc/p}{0.067}
\pndef{e14d/frozen-cifar100-10t-cil/uniform/shared/adam0-vs-adaml21e-4/acc/wins}{7/10}
\pndef{e14d/frozen-cifar100-10t-cil/uniform/shared/adam0-vs-adaml21e-4/probe/ci}{[0.0, 0.0]}
\pndef{e14d/frozen-cifar100-10t-cil/uniform/shared/adam0-vs-adaml21e-4/probe/diff}{0.0}
\pndef{e14d/frozen-cifar100-10t-cil/uniform/shared/adam0-vs-adaml21e-4/probe/hw}{0.0}
\pndef{e14d/frozen-cifar100-10t-cil/uniform/shared/adam0-vs-adaml21e-4/probe/n}{10}
\pndef{e14d/frozen-cifar100-10t-cil/uniform/shared/adam0-vs-adaml21e-4/probe/p}{--}
\pndef{e14d/frozen-cifar100-10t-cil/uniform/shared/adam0-vs-adaml21e-4/probe/wins}{0/10}
\pndef{e14d/frozen-cifar100-10t-cil/uniform/shared/adam0-vs-adamw0.05/acc/ci}{[0.0, $+$0.1]}
\pndef{e14d/frozen-cifar100-10t-cil/uniform/shared/adam0-vs-adamw0.05/acc/diff}{$+$0.1}
\pndef{e14d/frozen-cifar100-10t-cil/uniform/shared/adam0-vs-adamw0.05/acc/hw}{0.0}
\pndef{e14d/frozen-cifar100-10t-cil/uniform/shared/adam0-vs-adamw0.05/acc/n}{10}
\pndef{e14d/frozen-cifar100-10t-cil/uniform/shared/adam0-vs-adamw0.05/acc/p}{$<$0.001}
\pndef{e14d/frozen-cifar100-10t-cil/uniform/shared/adam0-vs-adamw0.05/acc/wins}{10/10}
\pndef{e14d/frozen-cifar100-10t-cil/uniform/shared/adam0-vs-adamw0.05/probe/ci}{[0.0, 0.0]}
\pndef{e14d/frozen-cifar100-10t-cil/uniform/shared/adam0-vs-adamw0.05/probe/diff}{0.0}
\pndef{e14d/frozen-cifar100-10t-cil/uniform/shared/adam0-vs-adamw0.05/probe/hw}{0.0}
\pndef{e14d/frozen-cifar100-10t-cil/uniform/shared/adam0-vs-adamw0.05/probe/n}{10}
\pndef{e14d/frozen-cifar100-10t-cil/uniform/shared/adam0-vs-adamw0.05/probe/p}{--}
\pndef{e14d/frozen-cifar100-10t-cil/uniform/shared/adam0-vs-adamw0.05/probe/wins}{0/10}
\pndef{e14d/frozen-cifar100-10t-cil/uniform/shared/adaml21e-4-vs-adam0/acc/ci}{[$-$0.3, 0.0]}
\pndef{e14d/frozen-cifar100-10t-cil/uniform/shared/adaml21e-4-vs-adam0/acc/diff}{$-$0.1}
\pndef{e14d/frozen-cifar100-10t-cil/uniform/shared/adaml21e-4-vs-adam0/acc/hw}{0.1}
\pndef{e14d/frozen-cifar100-10t-cil/uniform/shared/adaml21e-4-vs-adam0/acc/n}{10}
\pndef{e14d/frozen-cifar100-10t-cil/uniform/shared/adaml21e-4-vs-adam0/acc/p}{0.067}
\pndef{e14d/frozen-cifar100-10t-cil/uniform/shared/adaml21e-4-vs-adam0/acc/wins}{3/10}
\pndef{e14d/frozen-cifar100-10t-cil/uniform/shared/adaml21e-4-vs-adam0/probe/ci}{[0.0, 0.0]}
\pndef{e14d/frozen-cifar100-10t-cil/uniform/shared/adaml21e-4-vs-adam0/probe/diff}{0.0}
\pndef{e14d/frozen-cifar100-10t-cil/uniform/shared/adaml21e-4-vs-adam0/probe/hw}{0.0}
\pndef{e14d/frozen-cifar100-10t-cil/uniform/shared/adaml21e-4-vs-adam0/probe/n}{10}
\pndef{e14d/frozen-cifar100-10t-cil/uniform/shared/adaml21e-4-vs-adam0/probe/p}{--}
\pndef{e14d/frozen-cifar100-10t-cil/uniform/shared/adaml21e-4-vs-adam0/probe/wins}{0/10}
\pndef{e14d/frozen-cifar100-10t-cil/uniform/shared/adaml21e-4-vs-adamw0.05/acc/ci}{[$-$0.2, $+$0.1]}
\pndef{e14d/frozen-cifar100-10t-cil/uniform/shared/adaml21e-4-vs-adamw0.05/acc/diff}{0.0}
\pndef{e14d/frozen-cifar100-10t-cil/uniform/shared/adaml21e-4-vs-adamw0.05/acc/hw}{0.1}
\pndef{e14d/frozen-cifar100-10t-cil/uniform/shared/adaml21e-4-vs-adamw0.05/acc/n}{10}
\pndef{e14d/frozen-cifar100-10t-cil/uniform/shared/adaml21e-4-vs-adamw0.05/acc/p}{0.381}
\pndef{e14d/frozen-cifar100-10t-cil/uniform/shared/adaml21e-4-vs-adamw0.05/acc/wins}{3/10}
\pndef{e14d/frozen-cifar100-10t-cil/uniform/shared/adaml21e-4-vs-adamw0.05/probe/ci}{[0.0, 0.0]}
\pndef{e14d/frozen-cifar100-10t-cil/uniform/shared/adaml21e-4-vs-adamw0.05/probe/diff}{0.0}
\pndef{e14d/frozen-cifar100-10t-cil/uniform/shared/adaml21e-4-vs-adamw0.05/probe/hw}{0.0}
\pndef{e14d/frozen-cifar100-10t-cil/uniform/shared/adaml21e-4-vs-adamw0.05/probe/n}{10}
\pndef{e14d/frozen-cifar100-10t-cil/uniform/shared/adaml21e-4-vs-adamw0.05/probe/p}{--}
\pndef{e14d/frozen-cifar100-10t-cil/uniform/shared/adaml21e-4-vs-adamw0.05/probe/wins}{0/10}
\pndef{e14d/frozen-cifar100-10t-cil/uniform/shared/adamw0.05-vs-adam0/acc/ci}{[$-$0.1, 0.0]}
\pndef{e14d/frozen-cifar100-10t-cil/uniform/shared/adamw0.05-vs-adam0/acc/diff}{$-$0.1}
\pndef{e14d/frozen-cifar100-10t-cil/uniform/shared/adamw0.05-vs-adam0/acc/hw}{0.0}
\pndef{e14d/frozen-cifar100-10t-cil/uniform/shared/adamw0.05-vs-adam0/acc/n}{10}
\pndef{e14d/frozen-cifar100-10t-cil/uniform/shared/adamw0.05-vs-adam0/acc/p}{$<$0.001}
\pndef{e14d/frozen-cifar100-10t-cil/uniform/shared/adamw0.05-vs-adam0/acc/wins}{0/10}
\pndef{e14d/frozen-cifar100-10t-cil/uniform/shared/adamw0.05-vs-adam0/probe/ci}{[0.0, 0.0]}
\pndef{e14d/frozen-cifar100-10t-cil/uniform/shared/adamw0.05-vs-adam0/probe/diff}{0.0}
\pndef{e14d/frozen-cifar100-10t-cil/uniform/shared/adamw0.05-vs-adam0/probe/hw}{0.0}
\pndef{e14d/frozen-cifar100-10t-cil/uniform/shared/adamw0.05-vs-adam0/probe/n}{10}
\pndef{e14d/frozen-cifar100-10t-cil/uniform/shared/adamw0.05-vs-adam0/probe/p}{--}
\pndef{e14d/frozen-cifar100-10t-cil/uniform/shared/adamw0.05-vs-adam0/probe/wins}{0/10}
\pndef{e14d/frozen-cifar100-10t-cil/uniform/shared/adamw0.05-vs-adaml21e-4/acc/ci}{[$-$0.1, $+$0.2]}
\pndef{e14d/frozen-cifar100-10t-cil/uniform/shared/adamw0.05-vs-adaml21e-4/acc/diff}{0.0}
\pndef{e14d/frozen-cifar100-10t-cil/uniform/shared/adamw0.05-vs-adaml21e-4/acc/hw}{0.1}
\pndef{e14d/frozen-cifar100-10t-cil/uniform/shared/adamw0.05-vs-adaml21e-4/acc/n}{10}
\pndef{e14d/frozen-cifar100-10t-cil/uniform/shared/adamw0.05-vs-adaml21e-4/acc/p}{0.381}
\pndef{e14d/frozen-cifar100-10t-cil/uniform/shared/adamw0.05-vs-adaml21e-4/acc/wins}{7/10}
\pndef{e14d/frozen-cifar100-10t-cil/uniform/shared/adamw0.05-vs-adaml21e-4/probe/ci}{[0.0, 0.0]}
\pndef{e14d/frozen-cifar100-10t-cil/uniform/shared/adamw0.05-vs-adaml21e-4/probe/diff}{0.0}
\pndef{e14d/frozen-cifar100-10t-cil/uniform/shared/adamw0.05-vs-adaml21e-4/probe/hw}{0.0}
\pndef{e14d/frozen-cifar100-10t-cil/uniform/shared/adamw0.05-vs-adaml21e-4/probe/n}{10}
\pndef{e14d/frozen-cifar100-10t-cil/uniform/shared/adamw0.05-vs-adaml21e-4/probe/p}{--}
\pndef{e14d/frozen-cifar100-10t-cil/uniform/shared/adamw0.05-vs-adaml21e-4/probe/wins}{0/10}
\pndef{e14d/frozen-cifar100-10t-cil/uniform/shared_reinit/adam0-vs-adaml21e-4/acc/ci}{[0.0, 0.0]}
\pndef{e14d/frozen-cifar100-10t-cil/uniform/shared_reinit/adam0-vs-adaml21e-4/acc/diff}{0.0}
\pndef{e14d/frozen-cifar100-10t-cil/uniform/shared_reinit/adam0-vs-adaml21e-4/acc/hw}{0.0}
\pndef{e14d/frozen-cifar100-10t-cil/uniform/shared_reinit/adam0-vs-adaml21e-4/acc/n}{10}
\pndef{e14d/frozen-cifar100-10t-cil/uniform/shared_reinit/adam0-vs-adaml21e-4/acc/p}{$<$0.001}
\pndef{e14d/frozen-cifar100-10t-cil/uniform/shared_reinit/adam0-vs-adaml21e-4/acc/wins}{10/10}
\pndef{e14d/frozen-cifar100-10t-cil/uniform/shared_reinit/adam0-vs-adaml21e-4/probe/ci}{[0.0, 0.0]}
\pndef{e14d/frozen-cifar100-10t-cil/uniform/shared_reinit/adam0-vs-adaml21e-4/probe/diff}{0.0}
\pndef{e14d/frozen-cifar100-10t-cil/uniform/shared_reinit/adam0-vs-adaml21e-4/probe/hw}{0.0}
\pndef{e14d/frozen-cifar100-10t-cil/uniform/shared_reinit/adam0-vs-adaml21e-4/probe/n}{10}
\pndef{e14d/frozen-cifar100-10t-cil/uniform/shared_reinit/adam0-vs-adaml21e-4/probe/p}{--}
\pndef{e14d/frozen-cifar100-10t-cil/uniform/shared_reinit/adam0-vs-adaml21e-4/probe/wins}{0/10}
\pndef{e14d/frozen-cifar100-10t-cil/uniform/shared_reinit/adam0-vs-adamw0.05/acc/ci}{[0.0, $+$0.1]}
\pndef{e14d/frozen-cifar100-10t-cil/uniform/shared_reinit/adam0-vs-adamw0.05/acc/diff}{$+$0.1}
\pndef{e14d/frozen-cifar100-10t-cil/uniform/shared_reinit/adam0-vs-adamw0.05/acc/hw}{0.0}
\pndef{e14d/frozen-cifar100-10t-cil/uniform/shared_reinit/adam0-vs-adamw0.05/acc/n}{10}
\pndef{e14d/frozen-cifar100-10t-cil/uniform/shared_reinit/adam0-vs-adamw0.05/acc/p}{$<$0.001}
\pndef{e14d/frozen-cifar100-10t-cil/uniform/shared_reinit/adam0-vs-adamw0.05/acc/wins}{10/10}
\pndef{e14d/frozen-cifar100-10t-cil/uniform/shared_reinit/adam0-vs-adamw0.05/probe/ci}{[0.0, 0.0]}
\pndef{e14d/frozen-cifar100-10t-cil/uniform/shared_reinit/adam0-vs-adamw0.05/probe/diff}{0.0}
\pndef{e14d/frozen-cifar100-10t-cil/uniform/shared_reinit/adam0-vs-adamw0.05/probe/hw}{0.0}
\pndef{e14d/frozen-cifar100-10t-cil/uniform/shared_reinit/adam0-vs-adamw0.05/probe/n}{10}
\pndef{e14d/frozen-cifar100-10t-cil/uniform/shared_reinit/adam0-vs-adamw0.05/probe/p}{--}
\pndef{e14d/frozen-cifar100-10t-cil/uniform/shared_reinit/adam0-vs-adamw0.05/probe/wins}{0/10}
\pndef{e14d/frozen-cifar100-10t-cil/uniform/shared_reinit/adaml21e-4-vs-adam0/acc/ci}{[0.0, 0.0]}
\pndef{e14d/frozen-cifar100-10t-cil/uniform/shared_reinit/adaml21e-4-vs-adam0/acc/diff}{0.0}
\pndef{e14d/frozen-cifar100-10t-cil/uniform/shared_reinit/adaml21e-4-vs-adam0/acc/hw}{0.0}
\pndef{e14d/frozen-cifar100-10t-cil/uniform/shared_reinit/adaml21e-4-vs-adam0/acc/n}{10}
\pndef{e14d/frozen-cifar100-10t-cil/uniform/shared_reinit/adaml21e-4-vs-adam0/acc/p}{$<$0.001}
\pndef{e14d/frozen-cifar100-10t-cil/uniform/shared_reinit/adaml21e-4-vs-adam0/acc/wins}{0/10}
\pndef{e14d/frozen-cifar100-10t-cil/uniform/shared_reinit/adaml21e-4-vs-adam0/probe/ci}{[0.0, 0.0]}
\pndef{e14d/frozen-cifar100-10t-cil/uniform/shared_reinit/adaml21e-4-vs-adam0/probe/diff}{0.0}
\pndef{e14d/frozen-cifar100-10t-cil/uniform/shared_reinit/adaml21e-4-vs-adam0/probe/hw}{0.0}
\pndef{e14d/frozen-cifar100-10t-cil/uniform/shared_reinit/adaml21e-4-vs-adam0/probe/n}{10}
\pndef{e14d/frozen-cifar100-10t-cil/uniform/shared_reinit/adaml21e-4-vs-adam0/probe/p}{--}
\pndef{e14d/frozen-cifar100-10t-cil/uniform/shared_reinit/adaml21e-4-vs-adam0/probe/wins}{0/10}
\pndef{e14d/frozen-cifar100-10t-cil/uniform/shared_reinit/adaml21e-4-vs-adamw0.05/acc/ci}{[0.0, 0.0]}
\pndef{e14d/frozen-cifar100-10t-cil/uniform/shared_reinit/adaml21e-4-vs-adamw0.05/acc/diff}{0.0}
\pndef{e14d/frozen-cifar100-10t-cil/uniform/shared_reinit/adaml21e-4-vs-adamw0.05/acc/hw}{0.0}
\pndef{e14d/frozen-cifar100-10t-cil/uniform/shared_reinit/adaml21e-4-vs-adamw0.05/acc/n}{10}
\pndef{e14d/frozen-cifar100-10t-cil/uniform/shared_reinit/adaml21e-4-vs-adamw0.05/acc/p}{$<$0.001}
\pndef{e14d/frozen-cifar100-10t-cil/uniform/shared_reinit/adaml21e-4-vs-adamw0.05/acc/wins}{10/10}
\pndef{e14d/frozen-cifar100-10t-cil/uniform/shared_reinit/adaml21e-4-vs-adamw0.05/probe/ci}{[0.0, 0.0]}
\pndef{e14d/frozen-cifar100-10t-cil/uniform/shared_reinit/adaml21e-4-vs-adamw0.05/probe/diff}{0.0}
\pndef{e14d/frozen-cifar100-10t-cil/uniform/shared_reinit/adaml21e-4-vs-adamw0.05/probe/hw}{0.0}
\pndef{e14d/frozen-cifar100-10t-cil/uniform/shared_reinit/adaml21e-4-vs-adamw0.05/probe/n}{10}
\pndef{e14d/frozen-cifar100-10t-cil/uniform/shared_reinit/adaml21e-4-vs-adamw0.05/probe/p}{--}
\pndef{e14d/frozen-cifar100-10t-cil/uniform/shared_reinit/adaml21e-4-vs-adamw0.05/probe/wins}{0/10}
\pndef{e14d/frozen-cifar100-10t-cil/uniform/shared_reinit/adamw0.05-vs-adam0/acc/ci}{[$-$0.1, 0.0]}
\pndef{e14d/frozen-cifar100-10t-cil/uniform/shared_reinit/adamw0.05-vs-adam0/acc/diff}{$-$0.1}
\pndef{e14d/frozen-cifar100-10t-cil/uniform/shared_reinit/adamw0.05-vs-adam0/acc/hw}{0.0}
\pndef{e14d/frozen-cifar100-10t-cil/uniform/shared_reinit/adamw0.05-vs-adam0/acc/n}{10}
\pndef{e14d/frozen-cifar100-10t-cil/uniform/shared_reinit/adamw0.05-vs-adam0/acc/p}{$<$0.001}
\pndef{e14d/frozen-cifar100-10t-cil/uniform/shared_reinit/adamw0.05-vs-adam0/acc/wins}{0/10}
\pndef{e14d/frozen-cifar100-10t-cil/uniform/shared_reinit/adamw0.05-vs-adam0/probe/ci}{[0.0, 0.0]}
\pndef{e14d/frozen-cifar100-10t-cil/uniform/shared_reinit/adamw0.05-vs-adam0/probe/diff}{0.0}
\pndef{e14d/frozen-cifar100-10t-cil/uniform/shared_reinit/adamw0.05-vs-adam0/probe/hw}{0.0}
\pndef{e14d/frozen-cifar100-10t-cil/uniform/shared_reinit/adamw0.05-vs-adam0/probe/n}{10}
\pndef{e14d/frozen-cifar100-10t-cil/uniform/shared_reinit/adamw0.05-vs-adam0/probe/p}{--}
\pndef{e14d/frozen-cifar100-10t-cil/uniform/shared_reinit/adamw0.05-vs-adam0/probe/wins}{0/10}
\pndef{e14d/frozen-cifar100-10t-cil/uniform/shared_reinit/adamw0.05-vs-adaml21e-4/acc/ci}{[0.0, 0.0]}
\pndef{e14d/frozen-cifar100-10t-cil/uniform/shared_reinit/adamw0.05-vs-adaml21e-4/acc/diff}{0.0}
\pndef{e14d/frozen-cifar100-10t-cil/uniform/shared_reinit/adamw0.05-vs-adaml21e-4/acc/hw}{0.0}
\pndef{e14d/frozen-cifar100-10t-cil/uniform/shared_reinit/adamw0.05-vs-adaml21e-4/acc/n}{10}
\pndef{e14d/frozen-cifar100-10t-cil/uniform/shared_reinit/adamw0.05-vs-adaml21e-4/acc/p}{$<$0.001}
\pndef{e14d/frozen-cifar100-10t-cil/uniform/shared_reinit/adamw0.05-vs-adaml21e-4/acc/wins}{0/10}
\pndef{e14d/frozen-cifar100-10t-cil/uniform/shared_reinit/adamw0.05-vs-adaml21e-4/probe/ci}{[0.0, 0.0]}
\pndef{e14d/frozen-cifar100-10t-cil/uniform/shared_reinit/adamw0.05-vs-adaml21e-4/probe/diff}{0.0}
\pndef{e14d/frozen-cifar100-10t-cil/uniform/shared_reinit/adamw0.05-vs-adaml21e-4/probe/hw}{0.0}
\pndef{e14d/frozen-cifar100-10t-cil/uniform/shared_reinit/adamw0.05-vs-adaml21e-4/probe/n}{10}
\pndef{e14d/frozen-cifar100-10t-cil/uniform/shared_reinit/adamw0.05-vs-adaml21e-4/probe/p}{--}
\pndef{e14d/frozen-cifar100-10t-cil/uniform/shared_reinit/adamw0.05-vs-adaml21e-4/probe/wins}{0/10}
\pndef{e14d/frozen-cifar100-10t-keep/er/shared/adam0-vs-adaml21e-4/acc/ci}{[$-$0.2, 0.0]}
\pndef{e14d/frozen-cifar100-10t-keep/er/shared/adam0-vs-adaml21e-4/acc/diff}{$-$0.1}
\pndef{e14d/frozen-cifar100-10t-keep/er/shared/adam0-vs-adaml21e-4/acc/hw}{0.1}
\pndef{e14d/frozen-cifar100-10t-keep/er/shared/adam0-vs-adaml21e-4/acc/n}{10}
\pndef{e14d/frozen-cifar100-10t-keep/er/shared/adam0-vs-adaml21e-4/acc/p}{0.012}
\pndef{e14d/frozen-cifar100-10t-keep/er/shared/adam0-vs-adaml21e-4/acc/wins}{3/10}
\pndef{e14d/frozen-cifar100-10t-keep/er/shared/adam0-vs-adaml21e-4/probe/ci}{[0.0, 0.0]}
\pndef{e14d/frozen-cifar100-10t-keep/er/shared/adam0-vs-adaml21e-4/probe/diff}{0.0}
\pndef{e14d/frozen-cifar100-10t-keep/er/shared/adam0-vs-adaml21e-4/probe/hw}{0.0}
\pndef{e14d/frozen-cifar100-10t-keep/er/shared/adam0-vs-adaml21e-4/probe/n}{10}
\pndef{e14d/frozen-cifar100-10t-keep/er/shared/adam0-vs-adaml21e-4/probe/p}{--}
\pndef{e14d/frozen-cifar100-10t-keep/er/shared/adam0-vs-adaml21e-4/probe/wins}{0/10}
\pndef{e14d/frozen-cifar100-10t-keep/er/shared/adam0-vs-adamw0.05/acc/ci}{[0.0, 0.0]}
\pndef{e14d/frozen-cifar100-10t-keep/er/shared/adam0-vs-adamw0.05/acc/diff}{0.0}
\pndef{e14d/frozen-cifar100-10t-keep/er/shared/adam0-vs-adamw0.05/acc/hw}{0.0}
\pndef{e14d/frozen-cifar100-10t-keep/er/shared/adam0-vs-adamw0.05/acc/n}{10}
\pndef{e14d/frozen-cifar100-10t-keep/er/shared/adam0-vs-adamw0.05/acc/p}{0.676}
\pndef{e14d/frozen-cifar100-10t-keep/er/shared/adam0-vs-adamw0.05/acc/wins}{7/10}
\pndef{e14d/frozen-cifar100-10t-keep/er/shared/adam0-vs-adamw0.05/probe/ci}{[0.0, 0.0]}
\pndef{e14d/frozen-cifar100-10t-keep/er/shared/adam0-vs-adamw0.05/probe/diff}{0.0}
\pndef{e14d/frozen-cifar100-10t-keep/er/shared/adam0-vs-adamw0.05/probe/hw}{0.0}
\pndef{e14d/frozen-cifar100-10t-keep/er/shared/adam0-vs-adamw0.05/probe/n}{10}
\pndef{e14d/frozen-cifar100-10t-keep/er/shared/adam0-vs-adamw0.05/probe/p}{--}
\pndef{e14d/frozen-cifar100-10t-keep/er/shared/adam0-vs-adamw0.05/probe/wins}{0/10}
\pndef{e14d/frozen-cifar100-10t-keep/er/shared/adaml21e-4-vs-adam0/acc/ci}{[0.0, $+$0.2]}
\pndef{e14d/frozen-cifar100-10t-keep/er/shared/adaml21e-4-vs-adam0/acc/diff}{$+$0.1}
\pndef{e14d/frozen-cifar100-10t-keep/er/shared/adaml21e-4-vs-adam0/acc/hw}{0.1}
\pndef{e14d/frozen-cifar100-10t-keep/er/shared/adaml21e-4-vs-adam0/acc/n}{10}
\pndef{e14d/frozen-cifar100-10t-keep/er/shared/adaml21e-4-vs-adam0/acc/p}{0.012}
\pndef{e14d/frozen-cifar100-10t-keep/er/shared/adaml21e-4-vs-adam0/acc/wins}{7/10}
\pndef{e14d/frozen-cifar100-10t-keep/er/shared/adaml21e-4-vs-adam0/probe/ci}{[0.0, 0.0]}
\pndef{e14d/frozen-cifar100-10t-keep/er/shared/adaml21e-4-vs-adam0/probe/diff}{0.0}
\pndef{e14d/frozen-cifar100-10t-keep/er/shared/adaml21e-4-vs-adam0/probe/hw}{0.0}
\pndef{e14d/frozen-cifar100-10t-keep/er/shared/adaml21e-4-vs-adam0/probe/n}{10}
\pndef{e14d/frozen-cifar100-10t-keep/er/shared/adaml21e-4-vs-adam0/probe/p}{--}
\pndef{e14d/frozen-cifar100-10t-keep/er/shared/adaml21e-4-vs-adam0/probe/wins}{0/10}
\pndef{e14d/frozen-cifar100-10t-keep/er/shared/adaml21e-4-vs-adamw0.05/acc/ci}{[0.0, $+$0.2]}
\pndef{e14d/frozen-cifar100-10t-keep/er/shared/adaml21e-4-vs-adamw0.05/acc/diff}{$+$0.1}
\pndef{e14d/frozen-cifar100-10t-keep/er/shared/adaml21e-4-vs-adamw0.05/acc/hw}{0.1}
\pndef{e14d/frozen-cifar100-10t-keep/er/shared/adaml21e-4-vs-adamw0.05/acc/n}{10}
\pndef{e14d/frozen-cifar100-10t-keep/er/shared/adaml21e-4-vs-adamw0.05/acc/p}{0.006}
\pndef{e14d/frozen-cifar100-10t-keep/er/shared/adaml21e-4-vs-adamw0.05/acc/wins}{9/10}
\pndef{e14d/frozen-cifar100-10t-keep/er/shared/adaml21e-4-vs-adamw0.05/probe/ci}{[0.0, 0.0]}
\pndef{e14d/frozen-cifar100-10t-keep/er/shared/adaml21e-4-vs-adamw0.05/probe/diff}{0.0}
\pndef{e14d/frozen-cifar100-10t-keep/er/shared/adaml21e-4-vs-adamw0.05/probe/hw}{0.0}
\pndef{e14d/frozen-cifar100-10t-keep/er/shared/adaml21e-4-vs-adamw0.05/probe/n}{10}
\pndef{e14d/frozen-cifar100-10t-keep/er/shared/adaml21e-4-vs-adamw0.05/probe/p}{--}
\pndef{e14d/frozen-cifar100-10t-keep/er/shared/adaml21e-4-vs-adamw0.05/probe/wins}{0/10}
\pndef{e14d/frozen-cifar100-10t-keep/er/shared/adamw0.05-vs-adam0/acc/ci}{[0.0, 0.0]}
\pndef{e14d/frozen-cifar100-10t-keep/er/shared/adamw0.05-vs-adam0/acc/diff}{0.0}
\pndef{e14d/frozen-cifar100-10t-keep/er/shared/adamw0.05-vs-adam0/acc/hw}{0.0}
\pndef{e14d/frozen-cifar100-10t-keep/er/shared/adamw0.05-vs-adam0/acc/n}{10}
\pndef{e14d/frozen-cifar100-10t-keep/er/shared/adamw0.05-vs-adam0/acc/p}{0.676}
\pndef{e14d/frozen-cifar100-10t-keep/er/shared/adamw0.05-vs-adam0/acc/wins}{3/10}
\pndef{e14d/frozen-cifar100-10t-keep/er/shared/adamw0.05-vs-adam0/probe/ci}{[0.0, 0.0]}
\pndef{e14d/frozen-cifar100-10t-keep/er/shared/adamw0.05-vs-adam0/probe/diff}{0.0}
\pndef{e14d/frozen-cifar100-10t-keep/er/shared/adamw0.05-vs-adam0/probe/hw}{0.0}
\pndef{e14d/frozen-cifar100-10t-keep/er/shared/adamw0.05-vs-adam0/probe/n}{10}
\pndef{e14d/frozen-cifar100-10t-keep/er/shared/adamw0.05-vs-adam0/probe/p}{--}
\pndef{e14d/frozen-cifar100-10t-keep/er/shared/adamw0.05-vs-adam0/probe/wins}{0/10}
\pndef{e14d/frozen-cifar100-10t-keep/er/shared/adamw0.05-vs-adaml21e-4/acc/ci}{[$-$0.2, 0.0]}
\pndef{e14d/frozen-cifar100-10t-keep/er/shared/adamw0.05-vs-adaml21e-4/acc/diff}{$-$0.1}
\pndef{e14d/frozen-cifar100-10t-keep/er/shared/adamw0.05-vs-adaml21e-4/acc/hw}{0.1}
\pndef{e14d/frozen-cifar100-10t-keep/er/shared/adamw0.05-vs-adaml21e-4/acc/n}{10}
\pndef{e14d/frozen-cifar100-10t-keep/er/shared/adamw0.05-vs-adaml21e-4/acc/p}{0.006}
\pndef{e14d/frozen-cifar100-10t-keep/er/shared/adamw0.05-vs-adaml21e-4/acc/wins}{0/10}
\pndef{e14d/frozen-cifar100-10t-keep/er/shared/adamw0.05-vs-adaml21e-4/probe/ci}{[0.0, 0.0]}
\pndef{e14d/frozen-cifar100-10t-keep/er/shared/adamw0.05-vs-adaml21e-4/probe/diff}{0.0}
\pndef{e14d/frozen-cifar100-10t-keep/er/shared/adamw0.05-vs-adaml21e-4/probe/hw}{0.0}
\pndef{e14d/frozen-cifar100-10t-keep/er/shared/adamw0.05-vs-adaml21e-4/probe/n}{10}
\pndef{e14d/frozen-cifar100-10t-keep/er/shared/adamw0.05-vs-adaml21e-4/probe/p}{--}
\pndef{e14d/frozen-cifar100-10t-keep/er/shared/adamw0.05-vs-adaml21e-4/probe/wins}{0/10}
\pndef{e14d/frozen-cifar100-10t-keep/uniform/shared/adam0-vs-adaml21e-4/acc/ci}{[$-$0.2, 0.0]}
\pndef{e14d/frozen-cifar100-10t-keep/uniform/shared/adam0-vs-adaml21e-4/acc/diff}{$-$0.1}
\pndef{e14d/frozen-cifar100-10t-keep/uniform/shared/adam0-vs-adaml21e-4/acc/hw}{0.1}
\pndef{e14d/frozen-cifar100-10t-keep/uniform/shared/adam0-vs-adaml21e-4/acc/n}{10}
\pndef{e14d/frozen-cifar100-10t-keep/uniform/shared/adam0-vs-adaml21e-4/acc/p}{0.021}
\pndef{e14d/frozen-cifar100-10t-keep/uniform/shared/adam0-vs-adaml21e-4/acc/wins}{2/10}
\pndef{e14d/frozen-cifar100-10t-keep/uniform/shared/adam0-vs-adaml21e-4/probe/ci}{[0.0, 0.0]}
\pndef{e14d/frozen-cifar100-10t-keep/uniform/shared/adam0-vs-adaml21e-4/probe/diff}{0.0}
\pndef{e14d/frozen-cifar100-10t-keep/uniform/shared/adam0-vs-adaml21e-4/probe/hw}{0.0}
\pndef{e14d/frozen-cifar100-10t-keep/uniform/shared/adam0-vs-adaml21e-4/probe/n}{10}
\pndef{e14d/frozen-cifar100-10t-keep/uniform/shared/adam0-vs-adaml21e-4/probe/p}{--}
\pndef{e14d/frozen-cifar100-10t-keep/uniform/shared/adam0-vs-adaml21e-4/probe/wins}{0/10}
\pndef{e14d/frozen-cifar100-10t-keep/uniform/shared/adam0-vs-adamw0.05/acc/ci}{[0.0, 0.0]}
\pndef{e14d/frozen-cifar100-10t-keep/uniform/shared/adam0-vs-adamw0.05/acc/diff}{0.0}
\pndef{e14d/frozen-cifar100-10t-keep/uniform/shared/adam0-vs-adamw0.05/acc/hw}{0.0}
\pndef{e14d/frozen-cifar100-10t-keep/uniform/shared/adam0-vs-adamw0.05/acc/n}{10}
\pndef{e14d/frozen-cifar100-10t-keep/uniform/shared/adam0-vs-adamw0.05/acc/p}{0.077}
\pndef{e14d/frozen-cifar100-10t-keep/uniform/shared/adam0-vs-adamw0.05/acc/wins}{2/10}
\pndef{e14d/frozen-cifar100-10t-keep/uniform/shared/adam0-vs-adamw0.05/probe/ci}{[0.0, 0.0]}
\pndef{e14d/frozen-cifar100-10t-keep/uniform/shared/adam0-vs-adamw0.05/probe/diff}{0.0}
\pndef{e14d/frozen-cifar100-10t-keep/uniform/shared/adam0-vs-adamw0.05/probe/hw}{0.0}
\pndef{e14d/frozen-cifar100-10t-keep/uniform/shared/adam0-vs-adamw0.05/probe/n}{10}
\pndef{e14d/frozen-cifar100-10t-keep/uniform/shared/adam0-vs-adamw0.05/probe/p}{--}
\pndef{e14d/frozen-cifar100-10t-keep/uniform/shared/adam0-vs-adamw0.05/probe/wins}{0/10}
\pndef{e14d/frozen-cifar100-10t-keep/uniform/shared/adaml21e-4-vs-adam0/acc/ci}{[0.0, $+$0.2]}
\pndef{e14d/frozen-cifar100-10t-keep/uniform/shared/adaml21e-4-vs-adam0/acc/diff}{$+$0.1}
\pndef{e14d/frozen-cifar100-10t-keep/uniform/shared/adaml21e-4-vs-adam0/acc/hw}{0.1}
\pndef{e14d/frozen-cifar100-10t-keep/uniform/shared/adaml21e-4-vs-adam0/acc/n}{10}
\pndef{e14d/frozen-cifar100-10t-keep/uniform/shared/adaml21e-4-vs-adam0/acc/p}{0.021}
\pndef{e14d/frozen-cifar100-10t-keep/uniform/shared/adaml21e-4-vs-adam0/acc/wins}{8/10}
\pndef{e14d/frozen-cifar100-10t-keep/uniform/shared/adaml21e-4-vs-adam0/probe/ci}{[0.0, 0.0]}
\pndef{e14d/frozen-cifar100-10t-keep/uniform/shared/adaml21e-4-vs-adam0/probe/diff}{0.0}
\pndef{e14d/frozen-cifar100-10t-keep/uniform/shared/adaml21e-4-vs-adam0/probe/hw}{0.0}
\pndef{e14d/frozen-cifar100-10t-keep/uniform/shared/adaml21e-4-vs-adam0/probe/n}{10}
\pndef{e14d/frozen-cifar100-10t-keep/uniform/shared/adaml21e-4-vs-adam0/probe/p}{--}
\pndef{e14d/frozen-cifar100-10t-keep/uniform/shared/adaml21e-4-vs-adam0/probe/wins}{0/10}
\pndef{e14d/frozen-cifar100-10t-keep/uniform/shared/adaml21e-4-vs-adamw0.05/acc/ci}{[0.0, $+$0.2]}
\pndef{e14d/frozen-cifar100-10t-keep/uniform/shared/adaml21e-4-vs-adamw0.05/acc/diff}{$+$0.1}
\pndef{e14d/frozen-cifar100-10t-keep/uniform/shared/adaml21e-4-vs-adamw0.05/acc/hw}{0.1}
\pndef{e14d/frozen-cifar100-10t-keep/uniform/shared/adaml21e-4-vs-adamw0.05/acc/n}{10}
\pndef{e14d/frozen-cifar100-10t-keep/uniform/shared/adaml21e-4-vs-adamw0.05/acc/p}{0.040}
\pndef{e14d/frozen-cifar100-10t-keep/uniform/shared/adaml21e-4-vs-adamw0.05/acc/wins}{7/10}
\pndef{e14d/frozen-cifar100-10t-keep/uniform/shared/adaml21e-4-vs-adamw0.05/probe/ci}{[0.0, 0.0]}
\pndef{e14d/frozen-cifar100-10t-keep/uniform/shared/adaml21e-4-vs-adamw0.05/probe/diff}{0.0}
\pndef{e14d/frozen-cifar100-10t-keep/uniform/shared/adaml21e-4-vs-adamw0.05/probe/hw}{0.0}
\pndef{e14d/frozen-cifar100-10t-keep/uniform/shared/adaml21e-4-vs-adamw0.05/probe/n}{10}
\pndef{e14d/frozen-cifar100-10t-keep/uniform/shared/adaml21e-4-vs-adamw0.05/probe/p}{--}
\pndef{e14d/frozen-cifar100-10t-keep/uniform/shared/adaml21e-4-vs-adamw0.05/probe/wins}{0/10}
\pndef{e14d/frozen-cifar100-10t-keep/uniform/shared/adamw0.05-vs-adam0/acc/ci}{[0.0, 0.0]}
\pndef{e14d/frozen-cifar100-10t-keep/uniform/shared/adamw0.05-vs-adam0/acc/diff}{0.0}
\pndef{e14d/frozen-cifar100-10t-keep/uniform/shared/adamw0.05-vs-adam0/acc/hw}{0.0}
\pndef{e14d/frozen-cifar100-10t-keep/uniform/shared/adamw0.05-vs-adam0/acc/n}{10}
\pndef{e14d/frozen-cifar100-10t-keep/uniform/shared/adamw0.05-vs-adam0/acc/p}{0.077}
\pndef{e14d/frozen-cifar100-10t-keep/uniform/shared/adamw0.05-vs-adam0/acc/wins}{6/10}
\pndef{e14d/frozen-cifar100-10t-keep/uniform/shared/adamw0.05-vs-adam0/probe/ci}{[0.0, 0.0]}
\pndef{e14d/frozen-cifar100-10t-keep/uniform/shared/adamw0.05-vs-adam0/probe/diff}{0.0}
\pndef{e14d/frozen-cifar100-10t-keep/uniform/shared/adamw0.05-vs-adam0/probe/hw}{0.0}
\pndef{e14d/frozen-cifar100-10t-keep/uniform/shared/adamw0.05-vs-adam0/probe/n}{10}
\pndef{e14d/frozen-cifar100-10t-keep/uniform/shared/adamw0.05-vs-adam0/probe/p}{--}
\pndef{e14d/frozen-cifar100-10t-keep/uniform/shared/adamw0.05-vs-adam0/probe/wins}{0/10}
\pndef{e14d/frozen-cifar100-10t-keep/uniform/shared/adamw0.05-vs-adaml21e-4/acc/ci}{[$-$0.2, 0.0]}
\pndef{e14d/frozen-cifar100-10t-keep/uniform/shared/adamw0.05-vs-adaml21e-4/acc/diff}{$-$0.1}
\pndef{e14d/frozen-cifar100-10t-keep/uniform/shared/adamw0.05-vs-adaml21e-4/acc/hw}{0.1}
\pndef{e14d/frozen-cifar100-10t-keep/uniform/shared/adamw0.05-vs-adaml21e-4/acc/n}{10}
\pndef{e14d/frozen-cifar100-10t-keep/uniform/shared/adamw0.05-vs-adaml21e-4/acc/p}{0.040}
\pndef{e14d/frozen-cifar100-10t-keep/uniform/shared/adamw0.05-vs-adaml21e-4/acc/wins}{3/10}
\pndef{e14d/frozen-cifar100-10t-keep/uniform/shared/adamw0.05-vs-adaml21e-4/probe/ci}{[0.0, 0.0]}
\pndef{e14d/frozen-cifar100-10t-keep/uniform/shared/adamw0.05-vs-adaml21e-4/probe/diff}{0.0}
\pndef{e14d/frozen-cifar100-10t-keep/uniform/shared/adamw0.05-vs-adaml21e-4/probe/hw}{0.0}
\pndef{e14d/frozen-cifar100-10t-keep/uniform/shared/adamw0.05-vs-adaml21e-4/probe/n}{10}
\pndef{e14d/frozen-cifar100-10t-keep/uniform/shared/adamw0.05-vs-adaml21e-4/probe/p}{--}
\pndef{e14d/frozen-cifar100-10t-keep/uniform/shared/adamw0.05-vs-adaml21e-4/probe/wins}{0/10}
\pndef{e14d/frozen-cifar100-10t/er/shared/adam0-vs-adaml21e-3/acc/ci}{[$+$0.4, $+$0.6]}
\pndef{e14d/frozen-cifar100-10t/er/shared/adam0-vs-adaml21e-3/acc/diff}{$+$0.5}
\pndef{e14d/frozen-cifar100-10t/er/shared/adam0-vs-adaml21e-3/acc/hw}{0.1}
\pndef{e14d/frozen-cifar100-10t/er/shared/adam0-vs-adaml21e-3/acc/n}{10}
\pndef{e14d/frozen-cifar100-10t/er/shared/adam0-vs-adaml21e-3/acc/p}{$<$0.001}
\pndef{e14d/frozen-cifar100-10t/er/shared/adam0-vs-adaml21e-3/acc/wins}{10/10}
\pndef{e14d/frozen-cifar100-10t/er/shared/adam0-vs-adaml21e-3/probe/ci}{[0.0, 0.0]}
\pndef{e14d/frozen-cifar100-10t/er/shared/adam0-vs-adaml21e-3/probe/diff}{0.0}
\pndef{e14d/frozen-cifar100-10t/er/shared/adam0-vs-adaml21e-3/probe/hw}{0.0}
\pndef{e14d/frozen-cifar100-10t/er/shared/adam0-vs-adaml21e-3/probe/n}{10}
\pndef{e14d/frozen-cifar100-10t/er/shared/adam0-vs-adaml21e-3/probe/p}{--}
\pndef{e14d/frozen-cifar100-10t/er/shared/adam0-vs-adaml21e-3/probe/wins}{0/10}
\pndef{e14d/frozen-cifar100-10t/er/shared/adam0-vs-adaml21e-4/acc/ci}{[$+$0.1, $+$0.3]}
\pndef{e14d/frozen-cifar100-10t/er/shared/adam0-vs-adaml21e-4/acc/diff}{$+$0.2}
\pndef{e14d/frozen-cifar100-10t/er/shared/adam0-vs-adaml21e-4/acc/hw}{0.1}
\pndef{e14d/frozen-cifar100-10t/er/shared/adam0-vs-adaml21e-4/acc/n}{10}
\pndef{e14d/frozen-cifar100-10t/er/shared/adam0-vs-adaml21e-4/acc/p}{0.003}
\pndef{e14d/frozen-cifar100-10t/er/shared/adam0-vs-adaml21e-4/acc/wins}{9/10}
\pndef{e14d/frozen-cifar100-10t/er/shared/adam0-vs-adaml21e-4/probe/ci}{[0.0, 0.0]}
\pndef{e14d/frozen-cifar100-10t/er/shared/adam0-vs-adaml21e-4/probe/diff}{0.0}
\pndef{e14d/frozen-cifar100-10t/er/shared/adam0-vs-adaml21e-4/probe/hw}{0.0}
\pndef{e14d/frozen-cifar100-10t/er/shared/adam0-vs-adaml21e-4/probe/n}{10}
\pndef{e14d/frozen-cifar100-10t/er/shared/adam0-vs-adaml21e-4/probe/p}{--}
\pndef{e14d/frozen-cifar100-10t/er/shared/adam0-vs-adaml21e-4/probe/wins}{0/10}
\pndef{e14d/frozen-cifar100-10t/er/shared/adam0-vs-adaml21e-5/acc/ci}{[$-$0.1, $+$0.1]}
\pndef{e14d/frozen-cifar100-10t/er/shared/adam0-vs-adaml21e-5/acc/diff}{0.0}
\pndef{e14d/frozen-cifar100-10t/er/shared/adam0-vs-adaml21e-5/acc/hw}{0.1}
\pndef{e14d/frozen-cifar100-10t/er/shared/adam0-vs-adaml21e-5/acc/n}{10}
\pndef{e14d/frozen-cifar100-10t/er/shared/adam0-vs-adaml21e-5/acc/p}{0.825}
\pndef{e14d/frozen-cifar100-10t/er/shared/adam0-vs-adaml21e-5/acc/wins}{4/10}
\pndef{e14d/frozen-cifar100-10t/er/shared/adam0-vs-adaml21e-5/probe/ci}{[0.0, 0.0]}
\pndef{e14d/frozen-cifar100-10t/er/shared/adam0-vs-adaml21e-5/probe/diff}{0.0}
\pndef{e14d/frozen-cifar100-10t/er/shared/adam0-vs-adaml21e-5/probe/hw}{0.0}
\pndef{e14d/frozen-cifar100-10t/er/shared/adam0-vs-adaml21e-5/probe/n}{10}
\pndef{e14d/frozen-cifar100-10t/er/shared/adam0-vs-adaml21e-5/probe/p}{--}
\pndef{e14d/frozen-cifar100-10t/er/shared/adam0-vs-adaml21e-5/probe/wins}{0/10}
\pndef{e14d/frozen-cifar100-10t/er/shared/adam0-vs-adamw0.01/acc/ci}{[0.0, 0.0]}
\pndef{e14d/frozen-cifar100-10t/er/shared/adam0-vs-adamw0.01/acc/diff}{0.0}
\pndef{e14d/frozen-cifar100-10t/er/shared/adam0-vs-adamw0.01/acc/hw}{0.0}
\pndef{e14d/frozen-cifar100-10t/er/shared/adam0-vs-adamw0.01/acc/n}{10}
\pndef{e14d/frozen-cifar100-10t/er/shared/adam0-vs-adamw0.01/acc/p}{0.066}
\pndef{e14d/frozen-cifar100-10t/er/shared/adam0-vs-adamw0.01/acc/wins}{7/10}
\pndef{e14d/frozen-cifar100-10t/er/shared/adam0-vs-adamw0.01/probe/ci}{[0.0, 0.0]}
\pndef{e14d/frozen-cifar100-10t/er/shared/adam0-vs-adamw0.01/probe/diff}{0.0}
\pndef{e14d/frozen-cifar100-10t/er/shared/adam0-vs-adamw0.01/probe/hw}{0.0}
\pndef{e14d/frozen-cifar100-10t/er/shared/adam0-vs-adamw0.01/probe/n}{10}
\pndef{e14d/frozen-cifar100-10t/er/shared/adam0-vs-adamw0.01/probe/p}{--}
\pndef{e14d/frozen-cifar100-10t/er/shared/adam0-vs-adamw0.01/probe/wins}{0/10}
\pndef{e14d/frozen-cifar100-10t/er/shared/adam0-vs-adamw0.05/acc/ci}{[0.0, 0.0]}
\pndef{e14d/frozen-cifar100-10t/er/shared/adam0-vs-adamw0.05/acc/diff}{0.0}
\pndef{e14d/frozen-cifar100-10t/er/shared/adam0-vs-adamw0.05/acc/hw}{0.0}
\pndef{e14d/frozen-cifar100-10t/er/shared/adam0-vs-adamw0.05/acc/n}{10}
\pndef{e14d/frozen-cifar100-10t/er/shared/adam0-vs-adamw0.05/acc/p}{0.013}
\pndef{e14d/frozen-cifar100-10t/er/shared/adam0-vs-adamw0.05/acc/wins}{9/10}
\pndef{e14d/frozen-cifar100-10t/er/shared/adam0-vs-adamw0.05/probe/ci}{[0.0, 0.0]}
\pndef{e14d/frozen-cifar100-10t/er/shared/adam0-vs-adamw0.05/probe/diff}{0.0}
\pndef{e14d/frozen-cifar100-10t/er/shared/adam0-vs-adamw0.05/probe/hw}{0.0}
\pndef{e14d/frozen-cifar100-10t/er/shared/adam0-vs-adamw0.05/probe/n}{10}
\pndef{e14d/frozen-cifar100-10t/er/shared/adam0-vs-adamw0.05/probe/p}{--}
\pndef{e14d/frozen-cifar100-10t/er/shared/adam0-vs-adamw0.05/probe/wins}{0/10}
\pndef{e14d/frozen-cifar100-10t/er/shared/adam0-vs-adamw0.1/acc/ci}{[0.0, $+$0.1]}
\pndef{e14d/frozen-cifar100-10t/er/shared/adam0-vs-adamw0.1/acc/diff}{0.0}
\pndef{e14d/frozen-cifar100-10t/er/shared/adam0-vs-adamw0.1/acc/hw}{0.0}
\pndef{e14d/frozen-cifar100-10t/er/shared/adam0-vs-adamw0.1/acc/n}{10}
\pndef{e14d/frozen-cifar100-10t/er/shared/adam0-vs-adamw0.1/acc/p}{0.011}
\pndef{e14d/frozen-cifar100-10t/er/shared/adam0-vs-adamw0.1/acc/wins}{8/10}
\pndef{e14d/frozen-cifar100-10t/er/shared/adam0-vs-adamw0.1/probe/ci}{[0.0, 0.0]}
\pndef{e14d/frozen-cifar100-10t/er/shared/adam0-vs-adamw0.1/probe/diff}{0.0}
\pndef{e14d/frozen-cifar100-10t/er/shared/adam0-vs-adamw0.1/probe/hw}{0.0}
\pndef{e14d/frozen-cifar100-10t/er/shared/adam0-vs-adamw0.1/probe/n}{10}
\pndef{e14d/frozen-cifar100-10t/er/shared/adam0-vs-adamw0.1/probe/p}{--}
\pndef{e14d/frozen-cifar100-10t/er/shared/adam0-vs-adamw0.1/probe/wins}{0/10}
\pndef{e14d/frozen-cifar100-10t/er/shared/adam0-vs-sgd1e-4/acc/ci}{[$-$0.7, $-$0.3]}
\pndef{e14d/frozen-cifar100-10t/er/shared/adam0-vs-sgd1e-4/acc/diff}{$-$0.5}
\pndef{e14d/frozen-cifar100-10t/er/shared/adam0-vs-sgd1e-4/acc/hw}{0.2}
\pndef{e14d/frozen-cifar100-10t/er/shared/adam0-vs-sgd1e-4/acc/n}{10}
\pndef{e14d/frozen-cifar100-10t/er/shared/adam0-vs-sgd1e-4/acc/p}{$<$0.001}
\pndef{e14d/frozen-cifar100-10t/er/shared/adam0-vs-sgd1e-4/acc/wins}{0/10}
\pndef{e14d/frozen-cifar100-10t/er/shared/adam0-vs-sgd1e-4/probe/ci}{[0.0, 0.0]}
\pndef{e14d/frozen-cifar100-10t/er/shared/adam0-vs-sgd1e-4/probe/diff}{0.0}
\pndef{e14d/frozen-cifar100-10t/er/shared/adam0-vs-sgd1e-4/probe/hw}{0.0}
\pndef{e14d/frozen-cifar100-10t/er/shared/adam0-vs-sgd1e-4/probe/n}{10}
\pndef{e14d/frozen-cifar100-10t/er/shared/adam0-vs-sgd1e-4/probe/p}{--}
\pndef{e14d/frozen-cifar100-10t/er/shared/adam0-vs-sgd1e-4/probe/wins}{0/10}
\pndef{e14d/frozen-cifar100-10t/er/shared/adaml21e-3-vs-adam0/acc/ci}{[$-$0.6, $-$0.4]}
\pndef{e14d/frozen-cifar100-10t/er/shared/adaml21e-3-vs-adam0/acc/diff}{$-$0.5}
\pndef{e14d/frozen-cifar100-10t/er/shared/adaml21e-3-vs-adam0/acc/hw}{0.1}
\pndef{e14d/frozen-cifar100-10t/er/shared/adaml21e-3-vs-adam0/acc/n}{10}
\pndef{e14d/frozen-cifar100-10t/er/shared/adaml21e-3-vs-adam0/acc/p}{$<$0.001}
\pndef{e14d/frozen-cifar100-10t/er/shared/adaml21e-3-vs-adam0/acc/wins}{0/10}
\pndef{e14d/frozen-cifar100-10t/er/shared/adaml21e-3-vs-adam0/probe/ci}{[0.0, 0.0]}
\pndef{e14d/frozen-cifar100-10t/er/shared/adaml21e-3-vs-adam0/probe/diff}{0.0}
\pndef{e14d/frozen-cifar100-10t/er/shared/adaml21e-3-vs-adam0/probe/hw}{0.0}
\pndef{e14d/frozen-cifar100-10t/er/shared/adaml21e-3-vs-adam0/probe/n}{10}
\pndef{e14d/frozen-cifar100-10t/er/shared/adaml21e-3-vs-adam0/probe/p}{--}
\pndef{e14d/frozen-cifar100-10t/er/shared/adaml21e-3-vs-adam0/probe/wins}{0/10}
\pndef{e14d/frozen-cifar100-10t/er/shared/adaml21e-3-vs-adaml21e-4/acc/ci}{[$-$0.3, $-$0.2]}
\pndef{e14d/frozen-cifar100-10t/er/shared/adaml21e-3-vs-adaml21e-4/acc/diff}{$-$0.3}
\pndef{e14d/frozen-cifar100-10t/er/shared/adaml21e-3-vs-adaml21e-4/acc/hw}{0.1}
\pndef{e14d/frozen-cifar100-10t/er/shared/adaml21e-3-vs-adaml21e-4/acc/n}{10}
\pndef{e14d/frozen-cifar100-10t/er/shared/adaml21e-3-vs-adaml21e-4/acc/p}{$<$0.001}
\pndef{e14d/frozen-cifar100-10t/er/shared/adaml21e-3-vs-adaml21e-4/acc/wins}{0/10}
\pndef{e14d/frozen-cifar100-10t/er/shared/adaml21e-3-vs-adaml21e-4/probe/ci}{[0.0, 0.0]}
\pndef{e14d/frozen-cifar100-10t/er/shared/adaml21e-3-vs-adaml21e-4/probe/diff}{0.0}
\pndef{e14d/frozen-cifar100-10t/er/shared/adaml21e-3-vs-adaml21e-4/probe/hw}{0.0}
\pndef{e14d/frozen-cifar100-10t/er/shared/adaml21e-3-vs-adaml21e-4/probe/n}{10}
\pndef{e14d/frozen-cifar100-10t/er/shared/adaml21e-3-vs-adaml21e-4/probe/p}{--}
\pndef{e14d/frozen-cifar100-10t/er/shared/adaml21e-3-vs-adaml21e-4/probe/wins}{0/10}
\pndef{e14d/frozen-cifar100-10t/er/shared/adaml21e-3-vs-adaml21e-5/acc/ci}{[$-$0.5, $-$0.4]}
\pndef{e14d/frozen-cifar100-10t/er/shared/adaml21e-3-vs-adaml21e-5/acc/diff}{$-$0.5}
\pndef{e14d/frozen-cifar100-10t/er/shared/adaml21e-3-vs-adaml21e-5/acc/hw}{0.1}
\pndef{e14d/frozen-cifar100-10t/er/shared/adaml21e-3-vs-adaml21e-5/acc/n}{10}
\pndef{e14d/frozen-cifar100-10t/er/shared/adaml21e-3-vs-adaml21e-5/acc/p}{$<$0.001}
\pndef{e14d/frozen-cifar100-10t/er/shared/adaml21e-3-vs-adaml21e-5/acc/wins}{0/10}
\pndef{e14d/frozen-cifar100-10t/er/shared/adaml21e-3-vs-adaml21e-5/probe/ci}{[0.0, 0.0]}
\pndef{e14d/frozen-cifar100-10t/er/shared/adaml21e-3-vs-adaml21e-5/probe/diff}{0.0}
\pndef{e14d/frozen-cifar100-10t/er/shared/adaml21e-3-vs-adaml21e-5/probe/hw}{0.0}
\pndef{e14d/frozen-cifar100-10t/er/shared/adaml21e-3-vs-adaml21e-5/probe/n}{10}
\pndef{e14d/frozen-cifar100-10t/er/shared/adaml21e-3-vs-adaml21e-5/probe/p}{--}
\pndef{e14d/frozen-cifar100-10t/er/shared/adaml21e-3-vs-adaml21e-5/probe/wins}{0/10}
\pndef{e14d/frozen-cifar100-10t/er/shared/adaml21e-3-vs-adamw0.01/acc/ci}{[$-$0.5, $-$0.3]}
\pndef{e14d/frozen-cifar100-10t/er/shared/adaml21e-3-vs-adamw0.01/acc/diff}{$-$0.4}
\pndef{e14d/frozen-cifar100-10t/er/shared/adaml21e-3-vs-adamw0.01/acc/hw}{0.1}
\pndef{e14d/frozen-cifar100-10t/er/shared/adaml21e-3-vs-adamw0.01/acc/n}{10}
\pndef{e14d/frozen-cifar100-10t/er/shared/adaml21e-3-vs-adamw0.01/acc/p}{$<$0.001}
\pndef{e14d/frozen-cifar100-10t/er/shared/adaml21e-3-vs-adamw0.01/acc/wins}{0/10}
\pndef{e14d/frozen-cifar100-10t/er/shared/adaml21e-3-vs-adamw0.01/probe/ci}{[0.0, 0.0]}
\pndef{e14d/frozen-cifar100-10t/er/shared/adaml21e-3-vs-adamw0.01/probe/diff}{0.0}
\pndef{e14d/frozen-cifar100-10t/er/shared/adaml21e-3-vs-adamw0.01/probe/hw}{0.0}
\pndef{e14d/frozen-cifar100-10t/er/shared/adaml21e-3-vs-adamw0.01/probe/n}{10}
\pndef{e14d/frozen-cifar100-10t/er/shared/adaml21e-3-vs-adamw0.01/probe/p}{--}
\pndef{e14d/frozen-cifar100-10t/er/shared/adaml21e-3-vs-adamw0.01/probe/wins}{0/10}
\pndef{e14d/frozen-cifar100-10t/er/shared/adaml21e-3-vs-adamw0.05/acc/ci}{[$-$0.5, $-$0.3]}
\pndef{e14d/frozen-cifar100-10t/er/shared/adaml21e-3-vs-adamw0.05/acc/diff}{$-$0.4}
\pndef{e14d/frozen-cifar100-10t/er/shared/adaml21e-3-vs-adamw0.05/acc/hw}{0.1}
\pndef{e14d/frozen-cifar100-10t/er/shared/adaml21e-3-vs-adamw0.05/acc/n}{10}
\pndef{e14d/frozen-cifar100-10t/er/shared/adaml21e-3-vs-adamw0.05/acc/p}{$<$0.001}
\pndef{e14d/frozen-cifar100-10t/er/shared/adaml21e-3-vs-adamw0.05/acc/wins}{0/10}
\pndef{e14d/frozen-cifar100-10t/er/shared/adaml21e-3-vs-adamw0.05/probe/ci}{[0.0, 0.0]}
\pndef{e14d/frozen-cifar100-10t/er/shared/adaml21e-3-vs-adamw0.05/probe/diff}{0.0}
\pndef{e14d/frozen-cifar100-10t/er/shared/adaml21e-3-vs-adamw0.05/probe/hw}{0.0}
\pndef{e14d/frozen-cifar100-10t/er/shared/adaml21e-3-vs-adamw0.05/probe/n}{10}
\pndef{e14d/frozen-cifar100-10t/er/shared/adaml21e-3-vs-adamw0.05/probe/p}{--}
\pndef{e14d/frozen-cifar100-10t/er/shared/adaml21e-3-vs-adamw0.05/probe/wins}{0/10}
\pndef{e14d/frozen-cifar100-10t/er/shared/adaml21e-3-vs-adamw0.1/acc/ci}{[$-$0.5, $-$0.3]}
\pndef{e14d/frozen-cifar100-10t/er/shared/adaml21e-3-vs-adamw0.1/acc/diff}{$-$0.4}
\pndef{e14d/frozen-cifar100-10t/er/shared/adaml21e-3-vs-adamw0.1/acc/hw}{0.1}
\pndef{e14d/frozen-cifar100-10t/er/shared/adaml21e-3-vs-adamw0.1/acc/n}{10}
\pndef{e14d/frozen-cifar100-10t/er/shared/adaml21e-3-vs-adamw0.1/acc/p}{$<$0.001}
\pndef{e14d/frozen-cifar100-10t/er/shared/adaml21e-3-vs-adamw0.1/acc/wins}{0/10}
\pndef{e14d/frozen-cifar100-10t/er/shared/adaml21e-3-vs-adamw0.1/probe/ci}{[0.0, 0.0]}
\pndef{e14d/frozen-cifar100-10t/er/shared/adaml21e-3-vs-adamw0.1/probe/diff}{0.0}
\pndef{e14d/frozen-cifar100-10t/er/shared/adaml21e-3-vs-adamw0.1/probe/hw}{0.0}
\pndef{e14d/frozen-cifar100-10t/er/shared/adaml21e-3-vs-adamw0.1/probe/n}{10}
\pndef{e14d/frozen-cifar100-10t/er/shared/adaml21e-3-vs-adamw0.1/probe/p}{--}
\pndef{e14d/frozen-cifar100-10t/er/shared/adaml21e-3-vs-adamw0.1/probe/wins}{0/10}
\pndef{e14d/frozen-cifar100-10t/er/shared/adaml21e-3-vs-sgd1e-4/acc/ci}{[$-$1.3, $-$0.7]}
\pndef{e14d/frozen-cifar100-10t/er/shared/adaml21e-3-vs-sgd1e-4/acc/diff}{$-$1.0}
\pndef{e14d/frozen-cifar100-10t/er/shared/adaml21e-3-vs-sgd1e-4/acc/hw}{0.3}
\pndef{e14d/frozen-cifar100-10t/er/shared/adaml21e-3-vs-sgd1e-4/acc/n}{10}
\pndef{e14d/frozen-cifar100-10t/er/shared/adaml21e-3-vs-sgd1e-4/acc/p}{$<$0.001}
\pndef{e14d/frozen-cifar100-10t/er/shared/adaml21e-3-vs-sgd1e-4/acc/wins}{0/10}
\pndef{e14d/frozen-cifar100-10t/er/shared/adaml21e-3-vs-sgd1e-4/probe/ci}{[0.0, 0.0]}
\pndef{e14d/frozen-cifar100-10t/er/shared/adaml21e-3-vs-sgd1e-4/probe/diff}{0.0}
\pndef{e14d/frozen-cifar100-10t/er/shared/adaml21e-3-vs-sgd1e-4/probe/hw}{0.0}
\pndef{e14d/frozen-cifar100-10t/er/shared/adaml21e-3-vs-sgd1e-4/probe/n}{10}
\pndef{e14d/frozen-cifar100-10t/er/shared/adaml21e-3-vs-sgd1e-4/probe/p}{--}
\pndef{e14d/frozen-cifar100-10t/er/shared/adaml21e-3-vs-sgd1e-4/probe/wins}{0/10}
\pndef{e14d/frozen-cifar100-10t/er/shared/adaml21e-4-vs-adam0/acc/ci}{[$-$0.3, $-$0.1]}
\pndef{e14d/frozen-cifar100-10t/er/shared/adaml21e-4-vs-adam0/acc/diff}{$-$0.2}
\pndef{e14d/frozen-cifar100-10t/er/shared/adaml21e-4-vs-adam0/acc/hw}{0.1}
\pndef{e14d/frozen-cifar100-10t/er/shared/adaml21e-4-vs-adam0/acc/n}{10}
\pndef{e14d/frozen-cifar100-10t/er/shared/adaml21e-4-vs-adam0/acc/p}{0.003}
\pndef{e14d/frozen-cifar100-10t/er/shared/adaml21e-4-vs-adam0/acc/wins}{1/10}
\pndef{e14d/frozen-cifar100-10t/er/shared/adaml21e-4-vs-adam0/probe/ci}{[0.0, 0.0]}
\pndef{e14d/frozen-cifar100-10t/er/shared/adaml21e-4-vs-adam0/probe/diff}{0.0}
\pndef{e14d/frozen-cifar100-10t/er/shared/adaml21e-4-vs-adam0/probe/hw}{0.0}
\pndef{e14d/frozen-cifar100-10t/er/shared/adaml21e-4-vs-adam0/probe/n}{10}
\pndef{e14d/frozen-cifar100-10t/er/shared/adaml21e-4-vs-adam0/probe/p}{--}
\pndef{e14d/frozen-cifar100-10t/er/shared/adaml21e-4-vs-adam0/probe/wins}{0/10}
\pndef{e14d/frozen-cifar100-10t/er/shared/adaml21e-4-vs-adaml21e-3/acc/ci}{[$+$0.2, $+$0.3]}
\pndef{e14d/frozen-cifar100-10t/er/shared/adaml21e-4-vs-adaml21e-3/acc/diff}{$+$0.3}
\pndef{e14d/frozen-cifar100-10t/er/shared/adaml21e-4-vs-adaml21e-3/acc/hw}{0.1}
\pndef{e14d/frozen-cifar100-10t/er/shared/adaml21e-4-vs-adaml21e-3/acc/n}{10}
\pndef{e14d/frozen-cifar100-10t/er/shared/adaml21e-4-vs-adaml21e-3/acc/p}{$<$0.001}
\pndef{e14d/frozen-cifar100-10t/er/shared/adaml21e-4-vs-adaml21e-3/acc/wins}{10/10}
\pndef{e14d/frozen-cifar100-10t/er/shared/adaml21e-4-vs-adaml21e-3/probe/ci}{[0.0, 0.0]}
\pndef{e14d/frozen-cifar100-10t/er/shared/adaml21e-4-vs-adaml21e-3/probe/diff}{0.0}
\pndef{e14d/frozen-cifar100-10t/er/shared/adaml21e-4-vs-adaml21e-3/probe/hw}{0.0}
\pndef{e14d/frozen-cifar100-10t/er/shared/adaml21e-4-vs-adaml21e-3/probe/n}{10}
\pndef{e14d/frozen-cifar100-10t/er/shared/adaml21e-4-vs-adaml21e-3/probe/p}{--}
\pndef{e14d/frozen-cifar100-10t/er/shared/adaml21e-4-vs-adaml21e-3/probe/wins}{0/10}
\pndef{e14d/frozen-cifar100-10t/er/shared/adaml21e-4-vs-adaml21e-5/acc/ci}{[$-$0.2, $-$0.2]}
\pndef{e14d/frozen-cifar100-10t/er/shared/adaml21e-4-vs-adaml21e-5/acc/diff}{$-$0.2}
\pndef{e14d/frozen-cifar100-10t/er/shared/adaml21e-4-vs-adaml21e-5/acc/hw}{0.0}
\pndef{e14d/frozen-cifar100-10t/er/shared/adaml21e-4-vs-adaml21e-5/acc/n}{10}
\pndef{e14d/frozen-cifar100-10t/er/shared/adaml21e-4-vs-adaml21e-5/acc/p}{$<$0.001}
\pndef{e14d/frozen-cifar100-10t/er/shared/adaml21e-4-vs-adaml21e-5/acc/wins}{0/10}
\pndef{e14d/frozen-cifar100-10t/er/shared/adaml21e-4-vs-adaml21e-5/probe/ci}{[0.0, 0.0]}
\pndef{e14d/frozen-cifar100-10t/er/shared/adaml21e-4-vs-adaml21e-5/probe/diff}{0.0}
\pndef{e14d/frozen-cifar100-10t/er/shared/adaml21e-4-vs-adaml21e-5/probe/hw}{0.0}
\pndef{e14d/frozen-cifar100-10t/er/shared/adaml21e-4-vs-adaml21e-5/probe/n}{10}
\pndef{e14d/frozen-cifar100-10t/er/shared/adaml21e-4-vs-adaml21e-5/probe/p}{--}
\pndef{e14d/frozen-cifar100-10t/er/shared/adaml21e-4-vs-adaml21e-5/probe/wins}{0/10}
\pndef{e14d/frozen-cifar100-10t/er/shared/adaml21e-4-vs-adamw0.01/acc/ci}{[$-$0.3, $-$0.1]}
\pndef{e14d/frozen-cifar100-10t/er/shared/adaml21e-4-vs-adamw0.01/acc/diff}{$-$0.2}
\pndef{e14d/frozen-cifar100-10t/er/shared/adaml21e-4-vs-adamw0.01/acc/hw}{0.1}
\pndef{e14d/frozen-cifar100-10t/er/shared/adaml21e-4-vs-adamw0.01/acc/n}{10}
\pndef{e14d/frozen-cifar100-10t/er/shared/adaml21e-4-vs-adamw0.01/acc/p}{0.006}
\pndef{e14d/frozen-cifar100-10t/er/shared/adaml21e-4-vs-adamw0.01/acc/wins}{1/10}
\pndef{e14d/frozen-cifar100-10t/er/shared/adaml21e-4-vs-adamw0.01/probe/ci}{[0.0, 0.0]}
\pndef{e14d/frozen-cifar100-10t/er/shared/adaml21e-4-vs-adamw0.01/probe/diff}{0.0}
\pndef{e14d/frozen-cifar100-10t/er/shared/adaml21e-4-vs-adamw0.01/probe/hw}{0.0}
\pndef{e14d/frozen-cifar100-10t/er/shared/adaml21e-4-vs-adamw0.01/probe/n}{10}
\pndef{e14d/frozen-cifar100-10t/er/shared/adaml21e-4-vs-adamw0.01/probe/p}{--}
\pndef{e14d/frozen-cifar100-10t/er/shared/adaml21e-4-vs-adamw0.01/probe/wins}{0/10}
\pndef{e14d/frozen-cifar100-10t/er/shared/adaml21e-4-vs-adamw0.05/acc/ci}{[$-$0.2, $-$0.1]}
\pndef{e14d/frozen-cifar100-10t/er/shared/adaml21e-4-vs-adamw0.05/acc/diff}{$-$0.2}
\pndef{e14d/frozen-cifar100-10t/er/shared/adaml21e-4-vs-adamw0.05/acc/hw}{0.1}
\pndef{e14d/frozen-cifar100-10t/er/shared/adaml21e-4-vs-adamw0.05/acc/n}{10}
\pndef{e14d/frozen-cifar100-10t/er/shared/adaml21e-4-vs-adamw0.05/acc/p}{0.004}
\pndef{e14d/frozen-cifar100-10t/er/shared/adaml21e-4-vs-adamw0.05/acc/wins}{1/10}
\pndef{e14d/frozen-cifar100-10t/er/shared/adaml21e-4-vs-adamw0.05/probe/ci}{[0.0, 0.0]}
\pndef{e14d/frozen-cifar100-10t/er/shared/adaml21e-4-vs-adamw0.05/probe/diff}{0.0}
\pndef{e14d/frozen-cifar100-10t/er/shared/adaml21e-4-vs-adamw0.05/probe/hw}{0.0}
\pndef{e14d/frozen-cifar100-10t/er/shared/adaml21e-4-vs-adamw0.05/probe/n}{10}
\pndef{e14d/frozen-cifar100-10t/er/shared/adaml21e-4-vs-adamw0.05/probe/p}{--}
\pndef{e14d/frozen-cifar100-10t/er/shared/adaml21e-4-vs-adamw0.05/probe/wins}{0/10}
\pndef{e14d/frozen-cifar100-10t/er/shared/adaml21e-4-vs-adamw0.1/acc/ci}{[$-$0.2, $-$0.1]}
\pndef{e14d/frozen-cifar100-10t/er/shared/adaml21e-4-vs-adamw0.1/acc/diff}{$-$0.1}
\pndef{e14d/frozen-cifar100-10t/er/shared/adaml21e-4-vs-adamw0.1/acc/hw}{0.1}
\pndef{e14d/frozen-cifar100-10t/er/shared/adaml21e-4-vs-adamw0.1/acc/n}{10}
\pndef{e14d/frozen-cifar100-10t/er/shared/adaml21e-4-vs-adamw0.1/acc/p}{0.006}
\pndef{e14d/frozen-cifar100-10t/er/shared/adaml21e-4-vs-adamw0.1/acc/wins}{1/10}
\pndef{e14d/frozen-cifar100-10t/er/shared/adaml21e-4-vs-adamw0.1/probe/ci}{[0.0, 0.0]}
\pndef{e14d/frozen-cifar100-10t/er/shared/adaml21e-4-vs-adamw0.1/probe/diff}{0.0}
\pndef{e14d/frozen-cifar100-10t/er/shared/adaml21e-4-vs-adamw0.1/probe/hw}{0.0}
\pndef{e14d/frozen-cifar100-10t/er/shared/adaml21e-4-vs-adamw0.1/probe/n}{10}
\pndef{e14d/frozen-cifar100-10t/er/shared/adaml21e-4-vs-adamw0.1/probe/p}{--}
\pndef{e14d/frozen-cifar100-10t/er/shared/adaml21e-4-vs-adamw0.1/probe/wins}{0/10}
\pndef{e14d/frozen-cifar100-10t/er/shared/adaml21e-4-vs-sgd1e-4/acc/ci}{[$-$1.0, $-$0.4]}
\pndef{e14d/frozen-cifar100-10t/er/shared/adaml21e-4-vs-sgd1e-4/acc/diff}{$-$0.7}
\pndef{e14d/frozen-cifar100-10t/er/shared/adaml21e-4-vs-sgd1e-4/acc/hw}{0.3}
\pndef{e14d/frozen-cifar100-10t/er/shared/adaml21e-4-vs-sgd1e-4/acc/n}{10}
\pndef{e14d/frozen-cifar100-10t/er/shared/adaml21e-4-vs-sgd1e-4/acc/p}{$<$0.001}
\pndef{e14d/frozen-cifar100-10t/er/shared/adaml21e-4-vs-sgd1e-4/acc/wins}{0/10}
\pndef{e14d/frozen-cifar100-10t/er/shared/adaml21e-4-vs-sgd1e-4/probe/ci}{[0.0, 0.0]}
\pndef{e14d/frozen-cifar100-10t/er/shared/adaml21e-4-vs-sgd1e-4/probe/diff}{0.0}
\pndef{e14d/frozen-cifar100-10t/er/shared/adaml21e-4-vs-sgd1e-4/probe/hw}{0.0}
\pndef{e14d/frozen-cifar100-10t/er/shared/adaml21e-4-vs-sgd1e-4/probe/n}{10}
\pndef{e14d/frozen-cifar100-10t/er/shared/adaml21e-4-vs-sgd1e-4/probe/p}{--}
\pndef{e14d/frozen-cifar100-10t/er/shared/adaml21e-4-vs-sgd1e-4/probe/wins}{0/10}
\pndef{e14d/frozen-cifar100-10t/er/shared/adaml21e-5-vs-adam0/acc/ci}{[$-$0.1, $+$0.1]}
\pndef{e14d/frozen-cifar100-10t/er/shared/adaml21e-5-vs-adam0/acc/diff}{0.0}
\pndef{e14d/frozen-cifar100-10t/er/shared/adaml21e-5-vs-adam0/acc/hw}{0.1}
\pndef{e14d/frozen-cifar100-10t/er/shared/adaml21e-5-vs-adam0/acc/n}{10}
\pndef{e14d/frozen-cifar100-10t/er/shared/adaml21e-5-vs-adam0/acc/p}{0.825}
\pndef{e14d/frozen-cifar100-10t/er/shared/adaml21e-5-vs-adam0/acc/wins}{6/10}
\pndef{e14d/frozen-cifar100-10t/er/shared/adaml21e-5-vs-adam0/probe/ci}{[0.0, 0.0]}
\pndef{e14d/frozen-cifar100-10t/er/shared/adaml21e-5-vs-adam0/probe/diff}{0.0}
\pndef{e14d/frozen-cifar100-10t/er/shared/adaml21e-5-vs-adam0/probe/hw}{0.0}
\pndef{e14d/frozen-cifar100-10t/er/shared/adaml21e-5-vs-adam0/probe/n}{10}
\pndef{e14d/frozen-cifar100-10t/er/shared/adaml21e-5-vs-adam0/probe/p}{--}
\pndef{e14d/frozen-cifar100-10t/er/shared/adaml21e-5-vs-adam0/probe/wins}{0/10}
\pndef{e14d/frozen-cifar100-10t/er/shared/adaml21e-5-vs-adaml21e-3/acc/ci}{[$+$0.4, $+$0.5]}
\pndef{e14d/frozen-cifar100-10t/er/shared/adaml21e-5-vs-adaml21e-3/acc/diff}{$+$0.5}
\pndef{e14d/frozen-cifar100-10t/er/shared/adaml21e-5-vs-adaml21e-3/acc/hw}{0.1}
\pndef{e14d/frozen-cifar100-10t/er/shared/adaml21e-5-vs-adaml21e-3/acc/n}{10}
\pndef{e14d/frozen-cifar100-10t/er/shared/adaml21e-5-vs-adaml21e-3/acc/p}{$<$0.001}
\pndef{e14d/frozen-cifar100-10t/er/shared/adaml21e-5-vs-adaml21e-3/acc/wins}{10/10}
\pndef{e14d/frozen-cifar100-10t/er/shared/adaml21e-5-vs-adaml21e-3/probe/ci}{[0.0, 0.0]}
\pndef{e14d/frozen-cifar100-10t/er/shared/adaml21e-5-vs-adaml21e-3/probe/diff}{0.0}
\pndef{e14d/frozen-cifar100-10t/er/shared/adaml21e-5-vs-adaml21e-3/probe/hw}{0.0}
\pndef{e14d/frozen-cifar100-10t/er/shared/adaml21e-5-vs-adaml21e-3/probe/n}{10}
\pndef{e14d/frozen-cifar100-10t/er/shared/adaml21e-5-vs-adaml21e-3/probe/p}{--}
\pndef{e14d/frozen-cifar100-10t/er/shared/adaml21e-5-vs-adaml21e-3/probe/wins}{0/10}
\pndef{e14d/frozen-cifar100-10t/er/shared/adaml21e-5-vs-adaml21e-4/acc/ci}{[$+$0.2, $+$0.2]}
\pndef{e14d/frozen-cifar100-10t/er/shared/adaml21e-5-vs-adaml21e-4/acc/diff}{$+$0.2}
\pndef{e14d/frozen-cifar100-10t/er/shared/adaml21e-5-vs-adaml21e-4/acc/hw}{0.0}
\pndef{e14d/frozen-cifar100-10t/er/shared/adaml21e-5-vs-adaml21e-4/acc/n}{10}
\pndef{e14d/frozen-cifar100-10t/er/shared/adaml21e-5-vs-adaml21e-4/acc/p}{$<$0.001}
\pndef{e14d/frozen-cifar100-10t/er/shared/adaml21e-5-vs-adaml21e-4/acc/wins}{10/10}
\pndef{e14d/frozen-cifar100-10t/er/shared/adaml21e-5-vs-adaml21e-4/probe/ci}{[0.0, 0.0]}
\pndef{e14d/frozen-cifar100-10t/er/shared/adaml21e-5-vs-adaml21e-4/probe/diff}{0.0}
\pndef{e14d/frozen-cifar100-10t/er/shared/adaml21e-5-vs-adaml21e-4/probe/hw}{0.0}
\pndef{e14d/frozen-cifar100-10t/er/shared/adaml21e-5-vs-adaml21e-4/probe/n}{10}
\pndef{e14d/frozen-cifar100-10t/er/shared/adaml21e-5-vs-adaml21e-4/probe/p}{--}
\pndef{e14d/frozen-cifar100-10t/er/shared/adaml21e-5-vs-adaml21e-4/probe/wins}{0/10}
\pndef{e14d/frozen-cifar100-10t/er/shared/adaml21e-5-vs-adamw0.01/acc/ci}{[$-$0.1, $+$0.1]}
\pndef{e14d/frozen-cifar100-10t/er/shared/adaml21e-5-vs-adamw0.01/acc/diff}{0.0}
\pndef{e14d/frozen-cifar100-10t/er/shared/adaml21e-5-vs-adamw0.01/acc/hw}{0.1}
\pndef{e14d/frozen-cifar100-10t/er/shared/adaml21e-5-vs-adamw0.01/acc/n}{10}
\pndef{e14d/frozen-cifar100-10t/er/shared/adaml21e-5-vs-adamw0.01/acc/p}{0.617}
\pndef{e14d/frozen-cifar100-10t/er/shared/adaml21e-5-vs-adamw0.01/acc/wins}{7/10}
\pndef{e14d/frozen-cifar100-10t/er/shared/adaml21e-5-vs-adamw0.01/probe/ci}{[0.0, 0.0]}
\pndef{e14d/frozen-cifar100-10t/er/shared/adaml21e-5-vs-adamw0.01/probe/diff}{0.0}
\pndef{e14d/frozen-cifar100-10t/er/shared/adaml21e-5-vs-adamw0.01/probe/hw}{0.0}
\pndef{e14d/frozen-cifar100-10t/er/shared/adaml21e-5-vs-adamw0.01/probe/n}{10}
\pndef{e14d/frozen-cifar100-10t/er/shared/adaml21e-5-vs-adamw0.01/probe/p}{--}
\pndef{e14d/frozen-cifar100-10t/er/shared/adaml21e-5-vs-adamw0.01/probe/wins}{0/10}
\pndef{e14d/frozen-cifar100-10t/er/shared/adaml21e-5-vs-adamw0.05/acc/ci}{[0.0, $+$0.1]}
\pndef{e14d/frozen-cifar100-10t/er/shared/adaml21e-5-vs-adamw0.05/acc/diff}{0.0}
\pndef{e14d/frozen-cifar100-10t/er/shared/adaml21e-5-vs-adamw0.05/acc/hw}{0.1}
\pndef{e14d/frozen-cifar100-10t/er/shared/adaml21e-5-vs-adamw0.05/acc/n}{10}
\pndef{e14d/frozen-cifar100-10t/er/shared/adaml21e-5-vs-adamw0.05/acc/p}{0.403}
\pndef{e14d/frozen-cifar100-10t/er/shared/adaml21e-5-vs-adamw0.05/acc/wins}{6/10}
\pndef{e14d/frozen-cifar100-10t/er/shared/adaml21e-5-vs-adamw0.05/probe/ci}{[0.0, 0.0]}
\pndef{e14d/frozen-cifar100-10t/er/shared/adaml21e-5-vs-adamw0.05/probe/diff}{0.0}
\pndef{e14d/frozen-cifar100-10t/er/shared/adaml21e-5-vs-adamw0.05/probe/hw}{0.0}
\pndef{e14d/frozen-cifar100-10t/er/shared/adaml21e-5-vs-adamw0.05/probe/n}{10}
\pndef{e14d/frozen-cifar100-10t/er/shared/adaml21e-5-vs-adamw0.05/probe/p}{--}
\pndef{e14d/frozen-cifar100-10t/er/shared/adaml21e-5-vs-adamw0.05/probe/wins}{0/10}
\pndef{e14d/frozen-cifar100-10t/er/shared/adaml21e-5-vs-adamw0.1/acc/ci}{[0.0, $+$0.1]}
\pndef{e14d/frozen-cifar100-10t/er/shared/adaml21e-5-vs-adamw0.1/acc/diff}{0.0}
\pndef{e14d/frozen-cifar100-10t/er/shared/adaml21e-5-vs-adamw0.1/acc/hw}{0.1}
\pndef{e14d/frozen-cifar100-10t/er/shared/adaml21e-5-vs-adamw0.1/acc/n}{10}
\pndef{e14d/frozen-cifar100-10t/er/shared/adaml21e-5-vs-adamw0.1/acc/p}{0.303}
\pndef{e14d/frozen-cifar100-10t/er/shared/adaml21e-5-vs-adamw0.1/acc/wins}{7/10}
\pndef{e14d/frozen-cifar100-10t/er/shared/adaml21e-5-vs-adamw0.1/probe/ci}{[0.0, 0.0]}
\pndef{e14d/frozen-cifar100-10t/er/shared/adaml21e-5-vs-adamw0.1/probe/diff}{0.0}
\pndef{e14d/frozen-cifar100-10t/er/shared/adaml21e-5-vs-adamw0.1/probe/hw}{0.0}
\pndef{e14d/frozen-cifar100-10t/er/shared/adaml21e-5-vs-adamw0.1/probe/n}{10}
\pndef{e14d/frozen-cifar100-10t/er/shared/adaml21e-5-vs-adamw0.1/probe/p}{--}
\pndef{e14d/frozen-cifar100-10t/er/shared/adaml21e-5-vs-adamw0.1/probe/wins}{0/10}
\pndef{e14d/frozen-cifar100-10t/er/shared/adaml21e-5-vs-sgd1e-4/acc/ci}{[$-$0.8, $-$0.3]}
\pndef{e14d/frozen-cifar100-10t/er/shared/adaml21e-5-vs-sgd1e-4/acc/diff}{$-$0.5}
\pndef{e14d/frozen-cifar100-10t/er/shared/adaml21e-5-vs-sgd1e-4/acc/hw}{0.3}
\pndef{e14d/frozen-cifar100-10t/er/shared/adaml21e-5-vs-sgd1e-4/acc/n}{10}
\pndef{e14d/frozen-cifar100-10t/er/shared/adaml21e-5-vs-sgd1e-4/acc/p}{0.002}
\pndef{e14d/frozen-cifar100-10t/er/shared/adaml21e-5-vs-sgd1e-4/acc/wins}{0/10}
\pndef{e14d/frozen-cifar100-10t/er/shared/adaml21e-5-vs-sgd1e-4/probe/ci}{[0.0, 0.0]}
\pndef{e14d/frozen-cifar100-10t/er/shared/adaml21e-5-vs-sgd1e-4/probe/diff}{0.0}
\pndef{e14d/frozen-cifar100-10t/er/shared/adaml21e-5-vs-sgd1e-4/probe/hw}{0.0}
\pndef{e14d/frozen-cifar100-10t/er/shared/adaml21e-5-vs-sgd1e-4/probe/n}{10}
\pndef{e14d/frozen-cifar100-10t/er/shared/adaml21e-5-vs-sgd1e-4/probe/p}{--}
\pndef{e14d/frozen-cifar100-10t/er/shared/adaml21e-5-vs-sgd1e-4/probe/wins}{0/10}
\pndef{e14d/frozen-cifar100-10t/er/shared/adamw0.01-vs-adam0/acc/ci}{[0.0, 0.0]}
\pndef{e14d/frozen-cifar100-10t/er/shared/adamw0.01-vs-adam0/acc/diff}{0.0}
\pndef{e14d/frozen-cifar100-10t/er/shared/adamw0.01-vs-adam0/acc/hw}{0.0}
\pndef{e14d/frozen-cifar100-10t/er/shared/adamw0.01-vs-adam0/acc/n}{10}
\pndef{e14d/frozen-cifar100-10t/er/shared/adamw0.01-vs-adam0/acc/p}{0.066}
\pndef{e14d/frozen-cifar100-10t/er/shared/adamw0.01-vs-adam0/acc/wins}{3/10}
\pndef{e14d/frozen-cifar100-10t/er/shared/adamw0.01-vs-adam0/probe/ci}{[0.0, 0.0]}
\pndef{e14d/frozen-cifar100-10t/er/shared/adamw0.01-vs-adam0/probe/diff}{0.0}
\pndef{e14d/frozen-cifar100-10t/er/shared/adamw0.01-vs-adam0/probe/hw}{0.0}
\pndef{e14d/frozen-cifar100-10t/er/shared/adamw0.01-vs-adam0/probe/n}{10}
\pndef{e14d/frozen-cifar100-10t/er/shared/adamw0.01-vs-adam0/probe/p}{--}
\pndef{e14d/frozen-cifar100-10t/er/shared/adamw0.01-vs-adam0/probe/wins}{0/10}
\pndef{e14d/frozen-cifar100-10t/er/shared/adamw0.01-vs-adaml21e-3/acc/ci}{[$+$0.3, $+$0.5]}
\pndef{e14d/frozen-cifar100-10t/er/shared/adamw0.01-vs-adaml21e-3/acc/diff}{$+$0.4}
\pndef{e14d/frozen-cifar100-10t/er/shared/adamw0.01-vs-adaml21e-3/acc/hw}{0.1}
\pndef{e14d/frozen-cifar100-10t/er/shared/adamw0.01-vs-adaml21e-3/acc/n}{10}
\pndef{e14d/frozen-cifar100-10t/er/shared/adamw0.01-vs-adaml21e-3/acc/p}{$<$0.001}
\pndef{e14d/frozen-cifar100-10t/er/shared/adamw0.01-vs-adaml21e-3/acc/wins}{10/10}
\pndef{e14d/frozen-cifar100-10t/er/shared/adamw0.01-vs-adaml21e-3/probe/ci}{[0.0, 0.0]}
\pndef{e14d/frozen-cifar100-10t/er/shared/adamw0.01-vs-adaml21e-3/probe/diff}{0.0}
\pndef{e14d/frozen-cifar100-10t/er/shared/adamw0.01-vs-adaml21e-3/probe/hw}{0.0}
\pndef{e14d/frozen-cifar100-10t/er/shared/adamw0.01-vs-adaml21e-3/probe/n}{10}
\pndef{e14d/frozen-cifar100-10t/er/shared/adamw0.01-vs-adaml21e-3/probe/p}{--}
\pndef{e14d/frozen-cifar100-10t/er/shared/adamw0.01-vs-adaml21e-3/probe/wins}{0/10}
\pndef{e14d/frozen-cifar100-10t/er/shared/adamw0.01-vs-adaml21e-4/acc/ci}{[$+$0.1, $+$0.3]}
\pndef{e14d/frozen-cifar100-10t/er/shared/adamw0.01-vs-adaml21e-4/acc/diff}{$+$0.2}
\pndef{e14d/frozen-cifar100-10t/er/shared/adamw0.01-vs-adaml21e-4/acc/hw}{0.1}
\pndef{e14d/frozen-cifar100-10t/er/shared/adamw0.01-vs-adaml21e-4/acc/n}{10}
\pndef{e14d/frozen-cifar100-10t/er/shared/adamw0.01-vs-adaml21e-4/acc/p}{0.006}
\pndef{e14d/frozen-cifar100-10t/er/shared/adamw0.01-vs-adaml21e-4/acc/wins}{9/10}
\pndef{e14d/frozen-cifar100-10t/er/shared/adamw0.01-vs-adaml21e-4/probe/ci}{[0.0, 0.0]}
\pndef{e14d/frozen-cifar100-10t/er/shared/adamw0.01-vs-adaml21e-4/probe/diff}{0.0}
\pndef{e14d/frozen-cifar100-10t/er/shared/adamw0.01-vs-adaml21e-4/probe/hw}{0.0}
\pndef{e14d/frozen-cifar100-10t/er/shared/adamw0.01-vs-adaml21e-4/probe/n}{10}
\pndef{e14d/frozen-cifar100-10t/er/shared/adamw0.01-vs-adaml21e-4/probe/p}{--}
\pndef{e14d/frozen-cifar100-10t/er/shared/adamw0.01-vs-adaml21e-4/probe/wins}{0/10}
\pndef{e14d/frozen-cifar100-10t/er/shared/adamw0.01-vs-adaml21e-5/acc/ci}{[$-$0.1, $+$0.1]}
\pndef{e14d/frozen-cifar100-10t/er/shared/adamw0.01-vs-adaml21e-5/acc/diff}{0.0}
\pndef{e14d/frozen-cifar100-10t/er/shared/adamw0.01-vs-adaml21e-5/acc/hw}{0.1}
\pndef{e14d/frozen-cifar100-10t/er/shared/adamw0.01-vs-adaml21e-5/acc/n}{10}
\pndef{e14d/frozen-cifar100-10t/er/shared/adamw0.01-vs-adaml21e-5/acc/p}{0.617}
\pndef{e14d/frozen-cifar100-10t/er/shared/adamw0.01-vs-adaml21e-5/acc/wins}{3/10}
\pndef{e14d/frozen-cifar100-10t/er/shared/adamw0.01-vs-adaml21e-5/probe/ci}{[0.0, 0.0]}
\pndef{e14d/frozen-cifar100-10t/er/shared/adamw0.01-vs-adaml21e-5/probe/diff}{0.0}
\pndef{e14d/frozen-cifar100-10t/er/shared/adamw0.01-vs-adaml21e-5/probe/hw}{0.0}
\pndef{e14d/frozen-cifar100-10t/er/shared/adamw0.01-vs-adaml21e-5/probe/n}{10}
\pndef{e14d/frozen-cifar100-10t/er/shared/adamw0.01-vs-adaml21e-5/probe/p}{--}
\pndef{e14d/frozen-cifar100-10t/er/shared/adamw0.01-vs-adaml21e-5/probe/wins}{0/10}
\pndef{e14d/frozen-cifar100-10t/er/shared/adamw0.01-vs-adamw0.05/acc/ci}{[0.0, 0.0]}
\pndef{e14d/frozen-cifar100-10t/er/shared/adamw0.01-vs-adamw0.05/acc/diff}{0.0}
\pndef{e14d/frozen-cifar100-10t/er/shared/adamw0.01-vs-adamw0.05/acc/hw}{0.0}
\pndef{e14d/frozen-cifar100-10t/er/shared/adamw0.01-vs-adamw0.05/acc/n}{10}
\pndef{e14d/frozen-cifar100-10t/er/shared/adamw0.01-vs-adamw0.05/acc/p}{0.252}
\pndef{e14d/frozen-cifar100-10t/er/shared/adamw0.01-vs-adamw0.05/acc/wins}{7/10}
\pndef{e14d/frozen-cifar100-10t/er/shared/adamw0.01-vs-adamw0.05/probe/ci}{[0.0, 0.0]}
\pndef{e14d/frozen-cifar100-10t/er/shared/adamw0.01-vs-adamw0.05/probe/diff}{0.0}
\pndef{e14d/frozen-cifar100-10t/er/shared/adamw0.01-vs-adamw0.05/probe/hw}{0.0}
\pndef{e14d/frozen-cifar100-10t/er/shared/adamw0.01-vs-adamw0.05/probe/n}{10}
\pndef{e14d/frozen-cifar100-10t/er/shared/adamw0.01-vs-adamw0.05/probe/p}{--}
\pndef{e14d/frozen-cifar100-10t/er/shared/adamw0.01-vs-adamw0.05/probe/wins}{0/10}
\pndef{e14d/frozen-cifar100-10t/er/shared/adamw0.01-vs-adamw0.1/acc/ci}{[0.0, 0.0]}
\pndef{e14d/frozen-cifar100-10t/er/shared/adamw0.01-vs-adamw0.1/acc/diff}{0.0}
\pndef{e14d/frozen-cifar100-10t/er/shared/adamw0.01-vs-adamw0.1/acc/hw}{0.0}
\pndef{e14d/frozen-cifar100-10t/er/shared/adamw0.01-vs-adamw0.1/acc/n}{10}
\pndef{e14d/frozen-cifar100-10t/er/shared/adamw0.01-vs-adamw0.1/acc/p}{0.124}
\pndef{e14d/frozen-cifar100-10t/er/shared/adamw0.01-vs-adamw0.1/acc/wins}{7/10}
\pndef{e14d/frozen-cifar100-10t/er/shared/adamw0.01-vs-adamw0.1/probe/ci}{[0.0, 0.0]}
\pndef{e14d/frozen-cifar100-10t/er/shared/adamw0.01-vs-adamw0.1/probe/diff}{0.0}
\pndef{e14d/frozen-cifar100-10t/er/shared/adamw0.01-vs-adamw0.1/probe/hw}{0.0}
\pndef{e14d/frozen-cifar100-10t/er/shared/adamw0.01-vs-adamw0.1/probe/n}{10}
\pndef{e14d/frozen-cifar100-10t/er/shared/adamw0.01-vs-adamw0.1/probe/p}{--}
\pndef{e14d/frozen-cifar100-10t/er/shared/adamw0.01-vs-adamw0.1/probe/wins}{0/10}
\pndef{e14d/frozen-cifar100-10t/er/shared/adamw0.01-vs-sgd1e-4/acc/ci}{[$-$0.7, $-$0.3]}
\pndef{e14d/frozen-cifar100-10t/er/shared/adamw0.01-vs-sgd1e-4/acc/diff}{$-$0.5}
\pndef{e14d/frozen-cifar100-10t/er/shared/adamw0.01-vs-sgd1e-4/acc/hw}{0.2}
\pndef{e14d/frozen-cifar100-10t/er/shared/adamw0.01-vs-sgd1e-4/acc/n}{10}
\pndef{e14d/frozen-cifar100-10t/er/shared/adamw0.01-vs-sgd1e-4/acc/p}{$<$0.001}
\pndef{e14d/frozen-cifar100-10t/er/shared/adamw0.01-vs-sgd1e-4/acc/wins}{0/10}
\pndef{e14d/frozen-cifar100-10t/er/shared/adamw0.01-vs-sgd1e-4/probe/ci}{[0.0, 0.0]}
\pndef{e14d/frozen-cifar100-10t/er/shared/adamw0.01-vs-sgd1e-4/probe/diff}{0.0}
\pndef{e14d/frozen-cifar100-10t/er/shared/adamw0.01-vs-sgd1e-4/probe/hw}{0.0}
\pndef{e14d/frozen-cifar100-10t/er/shared/adamw0.01-vs-sgd1e-4/probe/n}{10}
\pndef{e14d/frozen-cifar100-10t/er/shared/adamw0.01-vs-sgd1e-4/probe/p}{--}
\pndef{e14d/frozen-cifar100-10t/er/shared/adamw0.01-vs-sgd1e-4/probe/wins}{0/10}
\pndef{e14d/frozen-cifar100-10t/er/shared/adamw0.05-vs-adam0/acc/ci}{[0.0, 0.0]}
\pndef{e14d/frozen-cifar100-10t/er/shared/adamw0.05-vs-adam0/acc/diff}{0.0}
\pndef{e14d/frozen-cifar100-10t/er/shared/adamw0.05-vs-adam0/acc/hw}{0.0}
\pndef{e14d/frozen-cifar100-10t/er/shared/adamw0.05-vs-adam0/acc/n}{10}
\pndef{e14d/frozen-cifar100-10t/er/shared/adamw0.05-vs-adam0/acc/p}{0.013}
\pndef{e14d/frozen-cifar100-10t/er/shared/adamw0.05-vs-adam0/acc/wins}{1/10}
\pndef{e14d/frozen-cifar100-10t/er/shared/adamw0.05-vs-adam0/probe/ci}{[0.0, 0.0]}
\pndef{e14d/frozen-cifar100-10t/er/shared/adamw0.05-vs-adam0/probe/diff}{0.0}
\pndef{e14d/frozen-cifar100-10t/er/shared/adamw0.05-vs-adam0/probe/hw}{0.0}
\pndef{e14d/frozen-cifar100-10t/er/shared/adamw0.05-vs-adam0/probe/n}{10}
\pndef{e14d/frozen-cifar100-10t/er/shared/adamw0.05-vs-adam0/probe/p}{--}
\pndef{e14d/frozen-cifar100-10t/er/shared/adamw0.05-vs-adam0/probe/wins}{0/10}
\pndef{e14d/frozen-cifar100-10t/er/shared/adamw0.05-vs-adaml21e-3/acc/ci}{[$+$0.3, $+$0.5]}
\pndef{e14d/frozen-cifar100-10t/er/shared/adamw0.05-vs-adaml21e-3/acc/diff}{$+$0.4}
\pndef{e14d/frozen-cifar100-10t/er/shared/adamw0.05-vs-adaml21e-3/acc/hw}{0.1}
\pndef{e14d/frozen-cifar100-10t/er/shared/adamw0.05-vs-adaml21e-3/acc/n}{10}
\pndef{e14d/frozen-cifar100-10t/er/shared/adamw0.05-vs-adaml21e-3/acc/p}{$<$0.001}
\pndef{e14d/frozen-cifar100-10t/er/shared/adamw0.05-vs-adaml21e-3/acc/wins}{10/10}
\pndef{e14d/frozen-cifar100-10t/er/shared/adamw0.05-vs-adaml21e-3/probe/ci}{[0.0, 0.0]}
\pndef{e14d/frozen-cifar100-10t/er/shared/adamw0.05-vs-adaml21e-3/probe/diff}{0.0}
\pndef{e14d/frozen-cifar100-10t/er/shared/adamw0.05-vs-adaml21e-3/probe/hw}{0.0}
\pndef{e14d/frozen-cifar100-10t/er/shared/adamw0.05-vs-adaml21e-3/probe/n}{10}
\pndef{e14d/frozen-cifar100-10t/er/shared/adamw0.05-vs-adaml21e-3/probe/p}{--}
\pndef{e14d/frozen-cifar100-10t/er/shared/adamw0.05-vs-adaml21e-3/probe/wins}{0/10}
\pndef{e14d/frozen-cifar100-10t/er/shared/adamw0.05-vs-adaml21e-4/acc/ci}{[$+$0.1, $+$0.2]}
\pndef{e14d/frozen-cifar100-10t/er/shared/adamw0.05-vs-adaml21e-4/acc/diff}{$+$0.2}
\pndef{e14d/frozen-cifar100-10t/er/shared/adamw0.05-vs-adaml21e-4/acc/hw}{0.1}
\pndef{e14d/frozen-cifar100-10t/er/shared/adamw0.05-vs-adaml21e-4/acc/n}{10}
\pndef{e14d/frozen-cifar100-10t/er/shared/adamw0.05-vs-adaml21e-4/acc/p}{0.004}
\pndef{e14d/frozen-cifar100-10t/er/shared/adamw0.05-vs-adaml21e-4/acc/wins}{9/10}
\pndef{e14d/frozen-cifar100-10t/er/shared/adamw0.05-vs-adaml21e-4/probe/ci}{[0.0, 0.0]}
\pndef{e14d/frozen-cifar100-10t/er/shared/adamw0.05-vs-adaml21e-4/probe/diff}{0.0}
\pndef{e14d/frozen-cifar100-10t/er/shared/adamw0.05-vs-adaml21e-4/probe/hw}{0.0}
\pndef{e14d/frozen-cifar100-10t/er/shared/adamw0.05-vs-adaml21e-4/probe/n}{10}
\pndef{e14d/frozen-cifar100-10t/er/shared/adamw0.05-vs-adaml21e-4/probe/p}{--}
\pndef{e14d/frozen-cifar100-10t/er/shared/adamw0.05-vs-adaml21e-4/probe/wins}{0/10}
\pndef{e14d/frozen-cifar100-10t/er/shared/adamw0.05-vs-adaml21e-5/acc/ci}{[$-$0.1, 0.0]}
\pndef{e14d/frozen-cifar100-10t/er/shared/adamw0.05-vs-adaml21e-5/acc/diff}{0.0}
\pndef{e14d/frozen-cifar100-10t/er/shared/adamw0.05-vs-adaml21e-5/acc/hw}{0.1}
\pndef{e14d/frozen-cifar100-10t/er/shared/adamw0.05-vs-adaml21e-5/acc/n}{10}
\pndef{e14d/frozen-cifar100-10t/er/shared/adamw0.05-vs-adaml21e-5/acc/p}{0.403}
\pndef{e14d/frozen-cifar100-10t/er/shared/adamw0.05-vs-adaml21e-5/acc/wins}{3/10}
\pndef{e14d/frozen-cifar100-10t/er/shared/adamw0.05-vs-adaml21e-5/probe/ci}{[0.0, 0.0]}
\pndef{e14d/frozen-cifar100-10t/er/shared/adamw0.05-vs-adaml21e-5/probe/diff}{0.0}
\pndef{e14d/frozen-cifar100-10t/er/shared/adamw0.05-vs-adaml21e-5/probe/hw}{0.0}
\pndef{e14d/frozen-cifar100-10t/er/shared/adamw0.05-vs-adaml21e-5/probe/n}{10}
\pndef{e14d/frozen-cifar100-10t/er/shared/adamw0.05-vs-adaml21e-5/probe/p}{--}
\pndef{e14d/frozen-cifar100-10t/er/shared/adamw0.05-vs-adaml21e-5/probe/wins}{0/10}
\pndef{e14d/frozen-cifar100-10t/er/shared/adamw0.05-vs-adamw0.01/acc/ci}{[0.0, 0.0]}
\pndef{e14d/frozen-cifar100-10t/er/shared/adamw0.05-vs-adamw0.01/acc/diff}{0.0}
\pndef{e14d/frozen-cifar100-10t/er/shared/adamw0.05-vs-adamw0.01/acc/hw}{0.0}
\pndef{e14d/frozen-cifar100-10t/er/shared/adamw0.05-vs-adamw0.01/acc/n}{10}
\pndef{e14d/frozen-cifar100-10t/er/shared/adamw0.05-vs-adamw0.01/acc/p}{0.252}
\pndef{e14d/frozen-cifar100-10t/er/shared/adamw0.05-vs-adamw0.01/acc/wins}{3/10}
\pndef{e14d/frozen-cifar100-10t/er/shared/adamw0.05-vs-adamw0.01/probe/ci}{[0.0, 0.0]}
\pndef{e14d/frozen-cifar100-10t/er/shared/adamw0.05-vs-adamw0.01/probe/diff}{0.0}
\pndef{e14d/frozen-cifar100-10t/er/shared/adamw0.05-vs-adamw0.01/probe/hw}{0.0}
\pndef{e14d/frozen-cifar100-10t/er/shared/adamw0.05-vs-adamw0.01/probe/n}{10}
\pndef{e14d/frozen-cifar100-10t/er/shared/adamw0.05-vs-adamw0.01/probe/p}{--}
\pndef{e14d/frozen-cifar100-10t/er/shared/adamw0.05-vs-adamw0.01/probe/wins}{0/10}
\pndef{e14d/frozen-cifar100-10t/er/shared/adamw0.05-vs-adamw0.1/acc/ci}{[0.0, 0.0]}
\pndef{e14d/frozen-cifar100-10t/er/shared/adamw0.05-vs-adamw0.1/acc/diff}{0.0}
\pndef{e14d/frozen-cifar100-10t/er/shared/adamw0.05-vs-adamw0.1/acc/hw}{0.0}
\pndef{e14d/frozen-cifar100-10t/er/shared/adamw0.05-vs-adamw0.1/acc/n}{10}
\pndef{e14d/frozen-cifar100-10t/er/shared/adamw0.05-vs-adamw0.1/acc/p}{0.182}
\pndef{e14d/frozen-cifar100-10t/er/shared/adamw0.05-vs-adamw0.1/acc/wins}{6/10}
\pndef{e14d/frozen-cifar100-10t/er/shared/adamw0.05-vs-adamw0.1/probe/ci}{[0.0, 0.0]}
\pndef{e14d/frozen-cifar100-10t/er/shared/adamw0.05-vs-adamw0.1/probe/diff}{0.0}
\pndef{e14d/frozen-cifar100-10t/er/shared/adamw0.05-vs-adamw0.1/probe/hw}{0.0}
\pndef{e14d/frozen-cifar100-10t/er/shared/adamw0.05-vs-adamw0.1/probe/n}{10}
\pndef{e14d/frozen-cifar100-10t/er/shared/adamw0.05-vs-adamw0.1/probe/p}{--}
\pndef{e14d/frozen-cifar100-10t/er/shared/adamw0.05-vs-adamw0.1/probe/wins}{0/10}
\pndef{e14d/frozen-cifar100-10t/er/shared/adamw0.05-vs-sgd1e-4/acc/ci}{[$-$0.8, $-$0.3]}
\pndef{e14d/frozen-cifar100-10t/er/shared/adamw0.05-vs-sgd1e-4/acc/diff}{$-$0.5}
\pndef{e14d/frozen-cifar100-10t/er/shared/adamw0.05-vs-sgd1e-4/acc/hw}{0.2}
\pndef{e14d/frozen-cifar100-10t/er/shared/adamw0.05-vs-sgd1e-4/acc/n}{10}
\pndef{e14d/frozen-cifar100-10t/er/shared/adamw0.05-vs-sgd1e-4/acc/p}{$<$0.001}
\pndef{e14d/frozen-cifar100-10t/er/shared/adamw0.05-vs-sgd1e-4/acc/wins}{0/10}
\pndef{e14d/frozen-cifar100-10t/er/shared/adamw0.05-vs-sgd1e-4/probe/ci}{[0.0, 0.0]}
\pndef{e14d/frozen-cifar100-10t/er/shared/adamw0.05-vs-sgd1e-4/probe/diff}{0.0}
\pndef{e14d/frozen-cifar100-10t/er/shared/adamw0.05-vs-sgd1e-4/probe/hw}{0.0}
\pndef{e14d/frozen-cifar100-10t/er/shared/adamw0.05-vs-sgd1e-4/probe/n}{10}
\pndef{e14d/frozen-cifar100-10t/er/shared/adamw0.05-vs-sgd1e-4/probe/p}{--}
\pndef{e14d/frozen-cifar100-10t/er/shared/adamw0.05-vs-sgd1e-4/probe/wins}{0/10}
\pndef{e14d/frozen-cifar100-10t/er/shared/adamw0.1-vs-adam0/acc/ci}{[$-$0.1, 0.0]}
\pndef{e14d/frozen-cifar100-10t/er/shared/adamw0.1-vs-adam0/acc/diff}{0.0}
\pndef{e14d/frozen-cifar100-10t/er/shared/adamw0.1-vs-adam0/acc/hw}{0.0}
\pndef{e14d/frozen-cifar100-10t/er/shared/adamw0.1-vs-adam0/acc/n}{10}
\pndef{e14d/frozen-cifar100-10t/er/shared/adamw0.1-vs-adam0/acc/p}{0.011}
\pndef{e14d/frozen-cifar100-10t/er/shared/adamw0.1-vs-adam0/acc/wins}{1/10}
\pndef{e14d/frozen-cifar100-10t/er/shared/adamw0.1-vs-adam0/probe/ci}{[0.0, 0.0]}
\pndef{e14d/frozen-cifar100-10t/er/shared/adamw0.1-vs-adam0/probe/diff}{0.0}
\pndef{e14d/frozen-cifar100-10t/er/shared/adamw0.1-vs-adam0/probe/hw}{0.0}
\pndef{e14d/frozen-cifar100-10t/er/shared/adamw0.1-vs-adam0/probe/n}{10}
\pndef{e14d/frozen-cifar100-10t/er/shared/adamw0.1-vs-adam0/probe/p}{--}
\pndef{e14d/frozen-cifar100-10t/er/shared/adamw0.1-vs-adam0/probe/wins}{0/10}
\pndef{e14d/frozen-cifar100-10t/er/shared/adamw0.1-vs-adaml21e-3/acc/ci}{[$+$0.3, $+$0.5]}
\pndef{e14d/frozen-cifar100-10t/er/shared/adamw0.1-vs-adaml21e-3/acc/diff}{$+$0.4}
\pndef{e14d/frozen-cifar100-10t/er/shared/adamw0.1-vs-adaml21e-3/acc/hw}{0.1}
\pndef{e14d/frozen-cifar100-10t/er/shared/adamw0.1-vs-adaml21e-3/acc/n}{10}
\pndef{e14d/frozen-cifar100-10t/er/shared/adamw0.1-vs-adaml21e-3/acc/p}{$<$0.001}
\pndef{e14d/frozen-cifar100-10t/er/shared/adamw0.1-vs-adaml21e-3/acc/wins}{10/10}
\pndef{e14d/frozen-cifar100-10t/er/shared/adamw0.1-vs-adaml21e-3/probe/ci}{[0.0, 0.0]}
\pndef{e14d/frozen-cifar100-10t/er/shared/adamw0.1-vs-adaml21e-3/probe/diff}{0.0}
\pndef{e14d/frozen-cifar100-10t/er/shared/adamw0.1-vs-adaml21e-3/probe/hw}{0.0}
\pndef{e14d/frozen-cifar100-10t/er/shared/adamw0.1-vs-adaml21e-3/probe/n}{10}
\pndef{e14d/frozen-cifar100-10t/er/shared/adamw0.1-vs-adaml21e-3/probe/p}{--}
\pndef{e14d/frozen-cifar100-10t/er/shared/adamw0.1-vs-adaml21e-3/probe/wins}{0/10}
\pndef{e14d/frozen-cifar100-10t/er/shared/adamw0.1-vs-adaml21e-4/acc/ci}{[$+$0.1, $+$0.2]}
\pndef{e14d/frozen-cifar100-10t/er/shared/adamw0.1-vs-adaml21e-4/acc/diff}{$+$0.1}
\pndef{e14d/frozen-cifar100-10t/er/shared/adamw0.1-vs-adaml21e-4/acc/hw}{0.1}
\pndef{e14d/frozen-cifar100-10t/er/shared/adamw0.1-vs-adaml21e-4/acc/n}{10}
\pndef{e14d/frozen-cifar100-10t/er/shared/adamw0.1-vs-adaml21e-4/acc/p}{0.006}
\pndef{e14d/frozen-cifar100-10t/er/shared/adamw0.1-vs-adaml21e-4/acc/wins}{9/10}
\pndef{e14d/frozen-cifar100-10t/er/shared/adamw0.1-vs-adaml21e-4/probe/ci}{[0.0, 0.0]}
\pndef{e14d/frozen-cifar100-10t/er/shared/adamw0.1-vs-adaml21e-4/probe/diff}{0.0}
\pndef{e14d/frozen-cifar100-10t/er/shared/adamw0.1-vs-adaml21e-4/probe/hw}{0.0}
\pndef{e14d/frozen-cifar100-10t/er/shared/adamw0.1-vs-adaml21e-4/probe/n}{10}
\pndef{e14d/frozen-cifar100-10t/er/shared/adamw0.1-vs-adaml21e-4/probe/p}{--}
\pndef{e14d/frozen-cifar100-10t/er/shared/adamw0.1-vs-adaml21e-4/probe/wins}{0/10}
\pndef{e14d/frozen-cifar100-10t/er/shared/adamw0.1-vs-adaml21e-5/acc/ci}{[$-$0.1, 0.0]}
\pndef{e14d/frozen-cifar100-10t/er/shared/adamw0.1-vs-adaml21e-5/acc/diff}{0.0}
\pndef{e14d/frozen-cifar100-10t/er/shared/adamw0.1-vs-adaml21e-5/acc/hw}{0.1}
\pndef{e14d/frozen-cifar100-10t/er/shared/adamw0.1-vs-adaml21e-5/acc/n}{10}
\pndef{e14d/frozen-cifar100-10t/er/shared/adamw0.1-vs-adaml21e-5/acc/p}{0.303}
\pndef{e14d/frozen-cifar100-10t/er/shared/adamw0.1-vs-adaml21e-5/acc/wins}{3/10}
\pndef{e14d/frozen-cifar100-10t/er/shared/adamw0.1-vs-adaml21e-5/probe/ci}{[0.0, 0.0]}
\pndef{e14d/frozen-cifar100-10t/er/shared/adamw0.1-vs-adaml21e-5/probe/diff}{0.0}
\pndef{e14d/frozen-cifar100-10t/er/shared/adamw0.1-vs-adaml21e-5/probe/hw}{0.0}
\pndef{e14d/frozen-cifar100-10t/er/shared/adamw0.1-vs-adaml21e-5/probe/n}{10}
\pndef{e14d/frozen-cifar100-10t/er/shared/adamw0.1-vs-adaml21e-5/probe/p}{--}
\pndef{e14d/frozen-cifar100-10t/er/shared/adamw0.1-vs-adaml21e-5/probe/wins}{0/10}
\pndef{e14d/frozen-cifar100-10t/er/shared/adamw0.1-vs-adamw0.01/acc/ci}{[0.0, 0.0]}
\pndef{e14d/frozen-cifar100-10t/er/shared/adamw0.1-vs-adamw0.01/acc/diff}{0.0}
\pndef{e14d/frozen-cifar100-10t/er/shared/adamw0.1-vs-adamw0.01/acc/hw}{0.0}
\pndef{e14d/frozen-cifar100-10t/er/shared/adamw0.1-vs-adamw0.01/acc/n}{10}
\pndef{e14d/frozen-cifar100-10t/er/shared/adamw0.1-vs-adamw0.01/acc/p}{0.124}
\pndef{e14d/frozen-cifar100-10t/er/shared/adamw0.1-vs-adamw0.01/acc/wins}{3/10}
\pndef{e14d/frozen-cifar100-10t/er/shared/adamw0.1-vs-adamw0.01/probe/ci}{[0.0, 0.0]}
\pndef{e14d/frozen-cifar100-10t/er/shared/adamw0.1-vs-adamw0.01/probe/diff}{0.0}
\pndef{e14d/frozen-cifar100-10t/er/shared/adamw0.1-vs-adamw0.01/probe/hw}{0.0}
\pndef{e14d/frozen-cifar100-10t/er/shared/adamw0.1-vs-adamw0.01/probe/n}{10}
\pndef{e14d/frozen-cifar100-10t/er/shared/adamw0.1-vs-adamw0.01/probe/p}{--}
\pndef{e14d/frozen-cifar100-10t/er/shared/adamw0.1-vs-adamw0.01/probe/wins}{0/10}
\pndef{e14d/frozen-cifar100-10t/er/shared/adamw0.1-vs-adamw0.05/acc/ci}{[0.0, 0.0]}
\pndef{e14d/frozen-cifar100-10t/er/shared/adamw0.1-vs-adamw0.05/acc/diff}{0.0}
\pndef{e14d/frozen-cifar100-10t/er/shared/adamw0.1-vs-adamw0.05/acc/hw}{0.0}
\pndef{e14d/frozen-cifar100-10t/er/shared/adamw0.1-vs-adamw0.05/acc/n}{10}
\pndef{e14d/frozen-cifar100-10t/er/shared/adamw0.1-vs-adamw0.05/acc/p}{0.182}
\pndef{e14d/frozen-cifar100-10t/er/shared/adamw0.1-vs-adamw0.05/acc/wins}{2/10}
\pndef{e14d/frozen-cifar100-10t/er/shared/adamw0.1-vs-adamw0.05/probe/ci}{[0.0, 0.0]}
\pndef{e14d/frozen-cifar100-10t/er/shared/adamw0.1-vs-adamw0.05/probe/diff}{0.0}
\pndef{e14d/frozen-cifar100-10t/er/shared/adamw0.1-vs-adamw0.05/probe/hw}{0.0}
\pndef{e14d/frozen-cifar100-10t/er/shared/adamw0.1-vs-adamw0.05/probe/n}{10}
\pndef{e14d/frozen-cifar100-10t/er/shared/adamw0.1-vs-adamw0.05/probe/p}{--}
\pndef{e14d/frozen-cifar100-10t/er/shared/adamw0.1-vs-adamw0.05/probe/wins}{0/10}
\pndef{e14d/frozen-cifar100-10t/er/shared/adamw0.1-vs-sgd1e-4/acc/ci}{[$-$0.8, $-$0.3]}
\pndef{e14d/frozen-cifar100-10t/er/shared/adamw0.1-vs-sgd1e-4/acc/diff}{$-$0.6}
\pndef{e14d/frozen-cifar100-10t/er/shared/adamw0.1-vs-sgd1e-4/acc/hw}{0.2}
\pndef{e14d/frozen-cifar100-10t/er/shared/adamw0.1-vs-sgd1e-4/acc/n}{10}
\pndef{e14d/frozen-cifar100-10t/er/shared/adamw0.1-vs-sgd1e-4/acc/p}{$<$0.001}
\pndef{e14d/frozen-cifar100-10t/er/shared/adamw0.1-vs-sgd1e-4/acc/wins}{0/10}
\pndef{e14d/frozen-cifar100-10t/er/shared/adamw0.1-vs-sgd1e-4/probe/ci}{[0.0, 0.0]}
\pndef{e14d/frozen-cifar100-10t/er/shared/adamw0.1-vs-sgd1e-4/probe/diff}{0.0}
\pndef{e14d/frozen-cifar100-10t/er/shared/adamw0.1-vs-sgd1e-4/probe/hw}{0.0}
\pndef{e14d/frozen-cifar100-10t/er/shared/adamw0.1-vs-sgd1e-4/probe/n}{10}
\pndef{e14d/frozen-cifar100-10t/er/shared/adamw0.1-vs-sgd1e-4/probe/p}{--}
\pndef{e14d/frozen-cifar100-10t/er/shared/adamw0.1-vs-sgd1e-4/probe/wins}{0/10}
\pndef{e14d/frozen-cifar100-10t/er/shared/sgd1e-4-vs-adam0/acc/ci}{[$+$0.3, $+$0.7]}
\pndef{e14d/frozen-cifar100-10t/er/shared/sgd1e-4-vs-adam0/acc/diff}{$+$0.5}
\pndef{e14d/frozen-cifar100-10t/er/shared/sgd1e-4-vs-adam0/acc/hw}{0.2}
\pndef{e14d/frozen-cifar100-10t/er/shared/sgd1e-4-vs-adam0/acc/n}{10}
\pndef{e14d/frozen-cifar100-10t/er/shared/sgd1e-4-vs-adam0/acc/p}{$<$0.001}
\pndef{e14d/frozen-cifar100-10t/er/shared/sgd1e-4-vs-adam0/acc/wins}{10/10}
\pndef{e14d/frozen-cifar100-10t/er/shared/sgd1e-4-vs-adam0/probe/ci}{[0.0, 0.0]}
\pndef{e14d/frozen-cifar100-10t/er/shared/sgd1e-4-vs-adam0/probe/diff}{0.0}
\pndef{e14d/frozen-cifar100-10t/er/shared/sgd1e-4-vs-adam0/probe/hw}{0.0}
\pndef{e14d/frozen-cifar100-10t/er/shared/sgd1e-4-vs-adam0/probe/n}{10}
\pndef{e14d/frozen-cifar100-10t/er/shared/sgd1e-4-vs-adam0/probe/p}{--}
\pndef{e14d/frozen-cifar100-10t/er/shared/sgd1e-4-vs-adam0/probe/wins}{0/10}
\pndef{e14d/frozen-cifar100-10t/er/shared/sgd1e-4-vs-adaml21e-3/acc/ci}{[$+$0.7, $+$1.3]}
\pndef{e14d/frozen-cifar100-10t/er/shared/sgd1e-4-vs-adaml21e-3/acc/diff}{$+$1.0}
\pndef{e14d/frozen-cifar100-10t/er/shared/sgd1e-4-vs-adaml21e-3/acc/hw}{0.3}
\pndef{e14d/frozen-cifar100-10t/er/shared/sgd1e-4-vs-adaml21e-3/acc/n}{10}
\pndef{e14d/frozen-cifar100-10t/er/shared/sgd1e-4-vs-adaml21e-3/acc/p}{$<$0.001}
\pndef{e14d/frozen-cifar100-10t/er/shared/sgd1e-4-vs-adaml21e-3/acc/wins}{10/10}
\pndef{e14d/frozen-cifar100-10t/er/shared/sgd1e-4-vs-adaml21e-3/probe/ci}{[0.0, 0.0]}
\pndef{e14d/frozen-cifar100-10t/er/shared/sgd1e-4-vs-adaml21e-3/probe/diff}{0.0}
\pndef{e14d/frozen-cifar100-10t/er/shared/sgd1e-4-vs-adaml21e-3/probe/hw}{0.0}
\pndef{e14d/frozen-cifar100-10t/er/shared/sgd1e-4-vs-adaml21e-3/probe/n}{10}
\pndef{e14d/frozen-cifar100-10t/er/shared/sgd1e-4-vs-adaml21e-3/probe/p}{--}
\pndef{e14d/frozen-cifar100-10t/er/shared/sgd1e-4-vs-adaml21e-3/probe/wins}{0/10}
\pndef{e14d/frozen-cifar100-10t/er/shared/sgd1e-4-vs-adaml21e-4/acc/ci}{[$+$0.4, $+$1.0]}
\pndef{e14d/frozen-cifar100-10t/er/shared/sgd1e-4-vs-adaml21e-4/acc/diff}{$+$0.7}
\pndef{e14d/frozen-cifar100-10t/er/shared/sgd1e-4-vs-adaml21e-4/acc/hw}{0.3}
\pndef{e14d/frozen-cifar100-10t/er/shared/sgd1e-4-vs-adaml21e-4/acc/n}{10}
\pndef{e14d/frozen-cifar100-10t/er/shared/sgd1e-4-vs-adaml21e-4/acc/p}{$<$0.001}
\pndef{e14d/frozen-cifar100-10t/er/shared/sgd1e-4-vs-adaml21e-4/acc/wins}{10/10}
\pndef{e14d/frozen-cifar100-10t/er/shared/sgd1e-4-vs-adaml21e-4/probe/ci}{[0.0, 0.0]}
\pndef{e14d/frozen-cifar100-10t/er/shared/sgd1e-4-vs-adaml21e-4/probe/diff}{0.0}
\pndef{e14d/frozen-cifar100-10t/er/shared/sgd1e-4-vs-adaml21e-4/probe/hw}{0.0}
\pndef{e14d/frozen-cifar100-10t/er/shared/sgd1e-4-vs-adaml21e-4/probe/n}{10}
\pndef{e14d/frozen-cifar100-10t/er/shared/sgd1e-4-vs-adaml21e-4/probe/p}{--}
\pndef{e14d/frozen-cifar100-10t/er/shared/sgd1e-4-vs-adaml21e-4/probe/wins}{0/10}
\pndef{e14d/frozen-cifar100-10t/er/shared/sgd1e-4-vs-adaml21e-5/acc/ci}{[$+$0.3, $+$0.8]}
\pndef{e14d/frozen-cifar100-10t/er/shared/sgd1e-4-vs-adaml21e-5/acc/diff}{$+$0.5}
\pndef{e14d/frozen-cifar100-10t/er/shared/sgd1e-4-vs-adaml21e-5/acc/hw}{0.3}
\pndef{e14d/frozen-cifar100-10t/er/shared/sgd1e-4-vs-adaml21e-5/acc/n}{10}
\pndef{e14d/frozen-cifar100-10t/er/shared/sgd1e-4-vs-adaml21e-5/acc/p}{0.002}
\pndef{e14d/frozen-cifar100-10t/er/shared/sgd1e-4-vs-adaml21e-5/acc/wins}{10/10}
\pndef{e14d/frozen-cifar100-10t/er/shared/sgd1e-4-vs-adaml21e-5/probe/ci}{[0.0, 0.0]}
\pndef{e14d/frozen-cifar100-10t/er/shared/sgd1e-4-vs-adaml21e-5/probe/diff}{0.0}
\pndef{e14d/frozen-cifar100-10t/er/shared/sgd1e-4-vs-adaml21e-5/probe/hw}{0.0}
\pndef{e14d/frozen-cifar100-10t/er/shared/sgd1e-4-vs-adaml21e-5/probe/n}{10}
\pndef{e14d/frozen-cifar100-10t/er/shared/sgd1e-4-vs-adaml21e-5/probe/p}{--}
\pndef{e14d/frozen-cifar100-10t/er/shared/sgd1e-4-vs-adaml21e-5/probe/wins}{0/10}
\pndef{e14d/frozen-cifar100-10t/er/shared/sgd1e-4-vs-adamw0.01/acc/ci}{[$+$0.3, $+$0.7]}
\pndef{e14d/frozen-cifar100-10t/er/shared/sgd1e-4-vs-adamw0.01/acc/diff}{$+$0.5}
\pndef{e14d/frozen-cifar100-10t/er/shared/sgd1e-4-vs-adamw0.01/acc/hw}{0.2}
\pndef{e14d/frozen-cifar100-10t/er/shared/sgd1e-4-vs-adamw0.01/acc/n}{10}
\pndef{e14d/frozen-cifar100-10t/er/shared/sgd1e-4-vs-adamw0.01/acc/p}{$<$0.001}
\pndef{e14d/frozen-cifar100-10t/er/shared/sgd1e-4-vs-adamw0.01/acc/wins}{10/10}
\pndef{e14d/frozen-cifar100-10t/er/shared/sgd1e-4-vs-adamw0.01/probe/ci}{[0.0, 0.0]}
\pndef{e14d/frozen-cifar100-10t/er/shared/sgd1e-4-vs-adamw0.01/probe/diff}{0.0}
\pndef{e14d/frozen-cifar100-10t/er/shared/sgd1e-4-vs-adamw0.01/probe/hw}{0.0}
\pndef{e14d/frozen-cifar100-10t/er/shared/sgd1e-4-vs-adamw0.01/probe/n}{10}
\pndef{e14d/frozen-cifar100-10t/er/shared/sgd1e-4-vs-adamw0.01/probe/p}{--}
\pndef{e14d/frozen-cifar100-10t/er/shared/sgd1e-4-vs-adamw0.01/probe/wins}{0/10}
\pndef{e14d/frozen-cifar100-10t/er/shared/sgd1e-4-vs-adamw0.05/acc/ci}{[$+$0.3, $+$0.8]}
\pndef{e14d/frozen-cifar100-10t/er/shared/sgd1e-4-vs-adamw0.05/acc/diff}{$+$0.5}
\pndef{e14d/frozen-cifar100-10t/er/shared/sgd1e-4-vs-adamw0.05/acc/hw}{0.2}
\pndef{e14d/frozen-cifar100-10t/er/shared/sgd1e-4-vs-adamw0.05/acc/n}{10}
\pndef{e14d/frozen-cifar100-10t/er/shared/sgd1e-4-vs-adamw0.05/acc/p}{$<$0.001}
\pndef{e14d/frozen-cifar100-10t/er/shared/sgd1e-4-vs-adamw0.05/acc/wins}{10/10}
\pndef{e14d/frozen-cifar100-10t/er/shared/sgd1e-4-vs-adamw0.05/probe/ci}{[0.0, 0.0]}
\pndef{e14d/frozen-cifar100-10t/er/shared/sgd1e-4-vs-adamw0.05/probe/diff}{0.0}
\pndef{e14d/frozen-cifar100-10t/er/shared/sgd1e-4-vs-adamw0.05/probe/hw}{0.0}
\pndef{e14d/frozen-cifar100-10t/er/shared/sgd1e-4-vs-adamw0.05/probe/n}{10}
\pndef{e14d/frozen-cifar100-10t/er/shared/sgd1e-4-vs-adamw0.05/probe/p}{--}
\pndef{e14d/frozen-cifar100-10t/er/shared/sgd1e-4-vs-adamw0.05/probe/wins}{0/10}
\pndef{e14d/frozen-cifar100-10t/er/shared/sgd1e-4-vs-adamw0.1/acc/ci}{[$+$0.3, $+$0.8]}
\pndef{e14d/frozen-cifar100-10t/er/shared/sgd1e-4-vs-adamw0.1/acc/diff}{$+$0.6}
\pndef{e14d/frozen-cifar100-10t/er/shared/sgd1e-4-vs-adamw0.1/acc/hw}{0.2}
\pndef{e14d/frozen-cifar100-10t/er/shared/sgd1e-4-vs-adamw0.1/acc/n}{10}
\pndef{e14d/frozen-cifar100-10t/er/shared/sgd1e-4-vs-adamw0.1/acc/p}{$<$0.001}
\pndef{e14d/frozen-cifar100-10t/er/shared/sgd1e-4-vs-adamw0.1/acc/wins}{10/10}
\pndef{e14d/frozen-cifar100-10t/er/shared/sgd1e-4-vs-adamw0.1/probe/ci}{[0.0, 0.0]}
\pndef{e14d/frozen-cifar100-10t/er/shared/sgd1e-4-vs-adamw0.1/probe/diff}{0.0}
\pndef{e14d/frozen-cifar100-10t/er/shared/sgd1e-4-vs-adamw0.1/probe/hw}{0.0}
\pndef{e14d/frozen-cifar100-10t/er/shared/sgd1e-4-vs-adamw0.1/probe/n}{10}
\pndef{e14d/frozen-cifar100-10t/er/shared/sgd1e-4-vs-adamw0.1/probe/p}{--}
\pndef{e14d/frozen-cifar100-10t/er/shared/sgd1e-4-vs-adamw0.1/probe/wins}{0/10}
\pndef{e14d/frozen-cifar100-10t/er/shared_reinit/adam0-vs-adaml21e-4/acc/ci}{[$+$0.2, $+$0.4]}
\pndef{e14d/frozen-cifar100-10t/er/shared_reinit/adam0-vs-adaml21e-4/acc/diff}{$+$0.3}
\pndef{e14d/frozen-cifar100-10t/er/shared_reinit/adam0-vs-adaml21e-4/acc/hw}{0.1}
\pndef{e14d/frozen-cifar100-10t/er/shared_reinit/adam0-vs-adaml21e-4/acc/n}{10}
\pndef{e14d/frozen-cifar100-10t/er/shared_reinit/adam0-vs-adaml21e-4/acc/p}{$<$0.001}
\pndef{e14d/frozen-cifar100-10t/er/shared_reinit/adam0-vs-adaml21e-4/acc/wins}{10/10}
\pndef{e14d/frozen-cifar100-10t/er/shared_reinit/adam0-vs-adaml21e-4/probe/ci}{[0.0, 0.0]}
\pndef{e14d/frozen-cifar100-10t/er/shared_reinit/adam0-vs-adaml21e-4/probe/diff}{0.0}
\pndef{e14d/frozen-cifar100-10t/er/shared_reinit/adam0-vs-adaml21e-4/probe/hw}{0.0}
\pndef{e14d/frozen-cifar100-10t/er/shared_reinit/adam0-vs-adaml21e-4/probe/n}{10}
\pndef{e14d/frozen-cifar100-10t/er/shared_reinit/adam0-vs-adaml21e-4/probe/p}{--}
\pndef{e14d/frozen-cifar100-10t/er/shared_reinit/adam0-vs-adaml21e-4/probe/wins}{0/10}
\pndef{e14d/frozen-cifar100-10t/er/shared_reinit/adam0-vs-adamw0.05/acc/ci}{[0.0, $+$0.1]}
\pndef{e14d/frozen-cifar100-10t/er/shared_reinit/adam0-vs-adamw0.05/acc/diff}{0.0}
\pndef{e14d/frozen-cifar100-10t/er/shared_reinit/adam0-vs-adamw0.05/acc/hw}{0.0}
\pndef{e14d/frozen-cifar100-10t/er/shared_reinit/adam0-vs-adamw0.05/acc/n}{10}
\pndef{e14d/frozen-cifar100-10t/er/shared_reinit/adam0-vs-adamw0.05/acc/p}{$<$0.001}
\pndef{e14d/frozen-cifar100-10t/er/shared_reinit/adam0-vs-adamw0.05/acc/wins}{10/10}
\pndef{e14d/frozen-cifar100-10t/er/shared_reinit/adam0-vs-adamw0.05/probe/ci}{[0.0, 0.0]}
\pndef{e14d/frozen-cifar100-10t/er/shared_reinit/adam0-vs-adamw0.05/probe/diff}{0.0}
\pndef{e14d/frozen-cifar100-10t/er/shared_reinit/adam0-vs-adamw0.05/probe/hw}{0.0}
\pndef{e14d/frozen-cifar100-10t/er/shared_reinit/adam0-vs-adamw0.05/probe/n}{10}
\pndef{e14d/frozen-cifar100-10t/er/shared_reinit/adam0-vs-adamw0.05/probe/p}{--}
\pndef{e14d/frozen-cifar100-10t/er/shared_reinit/adam0-vs-adamw0.05/probe/wins}{0/10}
\pndef{e14d/frozen-cifar100-10t/er/shared_reinit/adaml21e-4-vs-adam0/acc/ci}{[$-$0.4, $-$0.2]}
\pndef{e14d/frozen-cifar100-10t/er/shared_reinit/adaml21e-4-vs-adam0/acc/diff}{$-$0.3}
\pndef{e14d/frozen-cifar100-10t/er/shared_reinit/adaml21e-4-vs-adam0/acc/hw}{0.1}
\pndef{e14d/frozen-cifar100-10t/er/shared_reinit/adaml21e-4-vs-adam0/acc/n}{10}
\pndef{e14d/frozen-cifar100-10t/er/shared_reinit/adaml21e-4-vs-adam0/acc/p}{$<$0.001}
\pndef{e14d/frozen-cifar100-10t/er/shared_reinit/adaml21e-4-vs-adam0/acc/wins}{0/10}
\pndef{e14d/frozen-cifar100-10t/er/shared_reinit/adaml21e-4-vs-adam0/probe/ci}{[0.0, 0.0]}
\pndef{e14d/frozen-cifar100-10t/er/shared_reinit/adaml21e-4-vs-adam0/probe/diff}{0.0}
\pndef{e14d/frozen-cifar100-10t/er/shared_reinit/adaml21e-4-vs-adam0/probe/hw}{0.0}
\pndef{e14d/frozen-cifar100-10t/er/shared_reinit/adaml21e-4-vs-adam0/probe/n}{10}
\pndef{e14d/frozen-cifar100-10t/er/shared_reinit/adaml21e-4-vs-adam0/probe/p}{--}
\pndef{e14d/frozen-cifar100-10t/er/shared_reinit/adaml21e-4-vs-adam0/probe/wins}{0/10}
\pndef{e14d/frozen-cifar100-10t/er/shared_reinit/adaml21e-4-vs-adamw0.05/acc/ci}{[$-$0.3, $-$0.2]}
\pndef{e14d/frozen-cifar100-10t/er/shared_reinit/adaml21e-4-vs-adamw0.05/acc/diff}{$-$0.3}
\pndef{e14d/frozen-cifar100-10t/er/shared_reinit/adaml21e-4-vs-adamw0.05/acc/hw}{0.1}
\pndef{e14d/frozen-cifar100-10t/er/shared_reinit/adaml21e-4-vs-adamw0.05/acc/n}{10}
\pndef{e14d/frozen-cifar100-10t/er/shared_reinit/adaml21e-4-vs-adamw0.05/acc/p}{$<$0.001}
\pndef{e14d/frozen-cifar100-10t/er/shared_reinit/adaml21e-4-vs-adamw0.05/acc/wins}{0/10}
\pndef{e14d/frozen-cifar100-10t/er/shared_reinit/adaml21e-4-vs-adamw0.05/probe/ci}{[0.0, 0.0]}
\pndef{e14d/frozen-cifar100-10t/er/shared_reinit/adaml21e-4-vs-adamw0.05/probe/diff}{0.0}
\pndef{e14d/frozen-cifar100-10t/er/shared_reinit/adaml21e-4-vs-adamw0.05/probe/hw}{0.0}
\pndef{e14d/frozen-cifar100-10t/er/shared_reinit/adaml21e-4-vs-adamw0.05/probe/n}{10}
\pndef{e14d/frozen-cifar100-10t/er/shared_reinit/adaml21e-4-vs-adamw0.05/probe/p}{--}
\pndef{e14d/frozen-cifar100-10t/er/shared_reinit/adaml21e-4-vs-adamw0.05/probe/wins}{0/10}
\pndef{e14d/frozen-cifar100-10t/er/shared_reinit/adamw0.05-vs-adam0/acc/ci}{[$-$0.1, 0.0]}
\pndef{e14d/frozen-cifar100-10t/er/shared_reinit/adamw0.05-vs-adam0/acc/diff}{0.0}
\pndef{e14d/frozen-cifar100-10t/er/shared_reinit/adamw0.05-vs-adam0/acc/hw}{0.0}
\pndef{e14d/frozen-cifar100-10t/er/shared_reinit/adamw0.05-vs-adam0/acc/n}{10}
\pndef{e14d/frozen-cifar100-10t/er/shared_reinit/adamw0.05-vs-adam0/acc/p}{$<$0.001}
\pndef{e14d/frozen-cifar100-10t/er/shared_reinit/adamw0.05-vs-adam0/acc/wins}{0/10}
\pndef{e14d/frozen-cifar100-10t/er/shared_reinit/adamw0.05-vs-adam0/probe/ci}{[0.0, 0.0]}
\pndef{e14d/frozen-cifar100-10t/er/shared_reinit/adamw0.05-vs-adam0/probe/diff}{0.0}
\pndef{e14d/frozen-cifar100-10t/er/shared_reinit/adamw0.05-vs-adam0/probe/hw}{0.0}
\pndef{e14d/frozen-cifar100-10t/er/shared_reinit/adamw0.05-vs-adam0/probe/n}{10}
\pndef{e14d/frozen-cifar100-10t/er/shared_reinit/adamw0.05-vs-adam0/probe/p}{--}
\pndef{e14d/frozen-cifar100-10t/er/shared_reinit/adamw0.05-vs-adam0/probe/wins}{0/10}
\pndef{e14d/frozen-cifar100-10t/er/shared_reinit/adamw0.05-vs-adaml21e-4/acc/ci}{[$+$0.2, $+$0.3]}
\pndef{e14d/frozen-cifar100-10t/er/shared_reinit/adamw0.05-vs-adaml21e-4/acc/diff}{$+$0.3}
\pndef{e14d/frozen-cifar100-10t/er/shared_reinit/adamw0.05-vs-adaml21e-4/acc/hw}{0.1}
\pndef{e14d/frozen-cifar100-10t/er/shared_reinit/adamw0.05-vs-adaml21e-4/acc/n}{10}
\pndef{e14d/frozen-cifar100-10t/er/shared_reinit/adamw0.05-vs-adaml21e-4/acc/p}{$<$0.001}
\pndef{e14d/frozen-cifar100-10t/er/shared_reinit/adamw0.05-vs-adaml21e-4/acc/wins}{10/10}
\pndef{e14d/frozen-cifar100-10t/er/shared_reinit/adamw0.05-vs-adaml21e-4/probe/ci}{[0.0, 0.0]}
\pndef{e14d/frozen-cifar100-10t/er/shared_reinit/adamw0.05-vs-adaml21e-4/probe/diff}{0.0}
\pndef{e14d/frozen-cifar100-10t/er/shared_reinit/adamw0.05-vs-adaml21e-4/probe/hw}{0.0}
\pndef{e14d/frozen-cifar100-10t/er/shared_reinit/adamw0.05-vs-adaml21e-4/probe/n}{10}
\pndef{e14d/frozen-cifar100-10t/er/shared_reinit/adamw0.05-vs-adaml21e-4/probe/p}{--}
\pndef{e14d/frozen-cifar100-10t/er/shared_reinit/adamw0.05-vs-adaml21e-4/probe/wins}{0/10}
\pndef{e14d/frozen-cifar100-10t/uniform/shared/adam0-vs-adaml21e-3/acc/ci}{[$+$73.7, $+$75.4]}
\pndef{e14d/frozen-cifar100-10t/uniform/shared/adam0-vs-adaml21e-3/acc/diff}{$+$74.5}
\pndef{e14d/frozen-cifar100-10t/uniform/shared/adam0-vs-adaml21e-3/acc/hw}{0.9}
\pndef{e14d/frozen-cifar100-10t/uniform/shared/adam0-vs-adaml21e-3/acc/n}{10}
\pndef{e14d/frozen-cifar100-10t/uniform/shared/adam0-vs-adaml21e-3/acc/p}{$<$0.001}
\pndef{e14d/frozen-cifar100-10t/uniform/shared/adam0-vs-adaml21e-3/acc/wins}{10/10}
\pndef{e14d/frozen-cifar100-10t/uniform/shared/adam0-vs-adaml21e-3/probe/ci}{[0.0, 0.0]}
\pndef{e14d/frozen-cifar100-10t/uniform/shared/adam0-vs-adaml21e-3/probe/diff}{0.0}
\pndef{e14d/frozen-cifar100-10t/uniform/shared/adam0-vs-adaml21e-3/probe/hw}{0.0}
\pndef{e14d/frozen-cifar100-10t/uniform/shared/adam0-vs-adaml21e-3/probe/n}{10}
\pndef{e14d/frozen-cifar100-10t/uniform/shared/adam0-vs-adaml21e-3/probe/p}{--}
\pndef{e14d/frozen-cifar100-10t/uniform/shared/adam0-vs-adaml21e-3/probe/wins}{0/10}
\pndef{e14d/frozen-cifar100-10t/uniform/shared/adam0-vs-adaml21e-4/acc/ci}{[$+$78.0, $+$78.9]}
\pndef{e14d/frozen-cifar100-10t/uniform/shared/adam0-vs-adaml21e-4/acc/diff}{$+$78.4}
\pndef{e14d/frozen-cifar100-10t/uniform/shared/adam0-vs-adaml21e-4/acc/hw}{0.5}
\pndef{e14d/frozen-cifar100-10t/uniform/shared/adam0-vs-adaml21e-4/acc/n}{10}
\pndef{e14d/frozen-cifar100-10t/uniform/shared/adam0-vs-adaml21e-4/acc/p}{$<$0.001}
\pndef{e14d/frozen-cifar100-10t/uniform/shared/adam0-vs-adaml21e-4/acc/wins}{10/10}
\pndef{e14d/frozen-cifar100-10t/uniform/shared/adam0-vs-adaml21e-4/probe/ci}{[0.0, 0.0]}
\pndef{e14d/frozen-cifar100-10t/uniform/shared/adam0-vs-adaml21e-4/probe/diff}{0.0}
\pndef{e14d/frozen-cifar100-10t/uniform/shared/adam0-vs-adaml21e-4/probe/hw}{0.0}
\pndef{e14d/frozen-cifar100-10t/uniform/shared/adam0-vs-adaml21e-4/probe/n}{10}
\pndef{e14d/frozen-cifar100-10t/uniform/shared/adam0-vs-adaml21e-4/probe/p}{--}
\pndef{e14d/frozen-cifar100-10t/uniform/shared/adam0-vs-adaml21e-4/probe/wins}{0/10}
\pndef{e14d/frozen-cifar100-10t/uniform/shared/adam0-vs-adaml21e-5/acc/ci}{[$+$80.1, $+$80.8]}
\pndef{e14d/frozen-cifar100-10t/uniform/shared/adam0-vs-adaml21e-5/acc/diff}{$+$80.5}
\pndef{e14d/frozen-cifar100-10t/uniform/shared/adam0-vs-adaml21e-5/acc/hw}{0.3}
\pndef{e14d/frozen-cifar100-10t/uniform/shared/adam0-vs-adaml21e-5/acc/n}{10}
\pndef{e14d/frozen-cifar100-10t/uniform/shared/adam0-vs-adaml21e-5/acc/p}{$<$0.001}
\pndef{e14d/frozen-cifar100-10t/uniform/shared/adam0-vs-adaml21e-5/acc/wins}{10/10}
\pndef{e14d/frozen-cifar100-10t/uniform/shared/adam0-vs-adaml21e-5/probe/ci}{[0.0, 0.0]}
\pndef{e14d/frozen-cifar100-10t/uniform/shared/adam0-vs-adaml21e-5/probe/diff}{0.0}
\pndef{e14d/frozen-cifar100-10t/uniform/shared/adam0-vs-adaml21e-5/probe/hw}{0.0}
\pndef{e14d/frozen-cifar100-10t/uniform/shared/adam0-vs-adaml21e-5/probe/n}{10}
\pndef{e14d/frozen-cifar100-10t/uniform/shared/adam0-vs-adaml21e-5/probe/p}{--}
\pndef{e14d/frozen-cifar100-10t/uniform/shared/adam0-vs-adaml21e-5/probe/wins}{0/10}
\pndef{e14d/frozen-cifar100-10t/uniform/shared/adam0-vs-adamw0.01/acc/ci}{[0.0, 0.0]}
\pndef{e14d/frozen-cifar100-10t/uniform/shared/adam0-vs-adamw0.01/acc/diff}{0.0}
\pndef{e14d/frozen-cifar100-10t/uniform/shared/adam0-vs-adamw0.01/acc/hw}{0.0}
\pndef{e14d/frozen-cifar100-10t/uniform/shared/adam0-vs-adamw0.01/acc/n}{10}
\pndef{e14d/frozen-cifar100-10t/uniform/shared/adam0-vs-adamw0.01/acc/p}{0.095}
\pndef{e14d/frozen-cifar100-10t/uniform/shared/adam0-vs-adamw0.01/acc/wins}{2/10}
\pndef{e14d/frozen-cifar100-10t/uniform/shared/adam0-vs-adamw0.01/probe/ci}{[0.0, 0.0]}
\pndef{e14d/frozen-cifar100-10t/uniform/shared/adam0-vs-adamw0.01/probe/diff}{0.0}
\pndef{e14d/frozen-cifar100-10t/uniform/shared/adam0-vs-adamw0.01/probe/hw}{0.0}
\pndef{e14d/frozen-cifar100-10t/uniform/shared/adam0-vs-adamw0.01/probe/n}{10}
\pndef{e14d/frozen-cifar100-10t/uniform/shared/adam0-vs-adamw0.01/probe/p}{--}
\pndef{e14d/frozen-cifar100-10t/uniform/shared/adam0-vs-adamw0.01/probe/wins}{0/10}
\pndef{e14d/frozen-cifar100-10t/uniform/shared/adam0-vs-adamw0.05/acc/ci}{[$-$0.1, 0.0]}
\pndef{e14d/frozen-cifar100-10t/uniform/shared/adam0-vs-adamw0.05/acc/diff}{0.0}
\pndef{e14d/frozen-cifar100-10t/uniform/shared/adam0-vs-adamw0.05/acc/hw}{0.0}
\pndef{e14d/frozen-cifar100-10t/uniform/shared/adam0-vs-adamw0.05/acc/n}{10}
\pndef{e14d/frozen-cifar100-10t/uniform/shared/adam0-vs-adamw0.05/acc/p}{0.010}
\pndef{e14d/frozen-cifar100-10t/uniform/shared/adam0-vs-adamw0.05/acc/wins}{2/10}
\pndef{e14d/frozen-cifar100-10t/uniform/shared/adam0-vs-adamw0.05/probe/ci}{[0.0, 0.0]}
\pndef{e14d/frozen-cifar100-10t/uniform/shared/adam0-vs-adamw0.05/probe/diff}{0.0}
\pndef{e14d/frozen-cifar100-10t/uniform/shared/adam0-vs-adamw0.05/probe/hw}{0.0}
\pndef{e14d/frozen-cifar100-10t/uniform/shared/adam0-vs-adamw0.05/probe/n}{10}
\pndef{e14d/frozen-cifar100-10t/uniform/shared/adam0-vs-adamw0.05/probe/p}{--}
\pndef{e14d/frozen-cifar100-10t/uniform/shared/adam0-vs-adamw0.05/probe/wins}{0/10}
\pndef{e14d/frozen-cifar100-10t/uniform/shared/adam0-vs-adamw0.1/acc/ci}{[$-$0.1, 0.0]}
\pndef{e14d/frozen-cifar100-10t/uniform/shared/adam0-vs-adamw0.1/acc/diff}{$-$0.1}
\pndef{e14d/frozen-cifar100-10t/uniform/shared/adam0-vs-adamw0.1/acc/hw}{0.0}
\pndef{e14d/frozen-cifar100-10t/uniform/shared/adam0-vs-adamw0.1/acc/n}{10}
\pndef{e14d/frozen-cifar100-10t/uniform/shared/adam0-vs-adamw0.1/acc/p}{0.006}
\pndef{e14d/frozen-cifar100-10t/uniform/shared/adam0-vs-adamw0.1/acc/wins}{2/10}
\pndef{e14d/frozen-cifar100-10t/uniform/shared/adam0-vs-adamw0.1/probe/ci}{[0.0, 0.0]}
\pndef{e14d/frozen-cifar100-10t/uniform/shared/adam0-vs-adamw0.1/probe/diff}{0.0}
\pndef{e14d/frozen-cifar100-10t/uniform/shared/adam0-vs-adamw0.1/probe/hw}{0.0}
\pndef{e14d/frozen-cifar100-10t/uniform/shared/adam0-vs-adamw0.1/probe/n}{10}
\pndef{e14d/frozen-cifar100-10t/uniform/shared/adam0-vs-adamw0.1/probe/p}{--}
\pndef{e14d/frozen-cifar100-10t/uniform/shared/adam0-vs-adamw0.1/probe/wins}{0/10}
\pndef{e14d/frozen-cifar100-10t/uniform/shared/adam0-vs-sgd1e-4/acc/ci}{[$+$0.2, $+$0.4]}
\pndef{e14d/frozen-cifar100-10t/uniform/shared/adam0-vs-sgd1e-4/acc/diff}{$+$0.3}
\pndef{e14d/frozen-cifar100-10t/uniform/shared/adam0-vs-sgd1e-4/acc/hw}{0.1}
\pndef{e14d/frozen-cifar100-10t/uniform/shared/adam0-vs-sgd1e-4/acc/n}{10}
\pndef{e14d/frozen-cifar100-10t/uniform/shared/adam0-vs-sgd1e-4/acc/p}{$<$0.001}
\pndef{e14d/frozen-cifar100-10t/uniform/shared/adam0-vs-sgd1e-4/acc/wins}{10/10}
\pndef{e14d/frozen-cifar100-10t/uniform/shared/adam0-vs-sgd1e-4/probe/ci}{[0.0, 0.0]}
\pndef{e14d/frozen-cifar100-10t/uniform/shared/adam0-vs-sgd1e-4/probe/diff}{0.0}
\pndef{e14d/frozen-cifar100-10t/uniform/shared/adam0-vs-sgd1e-4/probe/hw}{0.0}
\pndef{e14d/frozen-cifar100-10t/uniform/shared/adam0-vs-sgd1e-4/probe/n}{10}
\pndef{e14d/frozen-cifar100-10t/uniform/shared/adam0-vs-sgd1e-4/probe/p}{--}
\pndef{e14d/frozen-cifar100-10t/uniform/shared/adam0-vs-sgd1e-4/probe/wins}{0/10}
\pndef{e14d/frozen-cifar100-10t/uniform/shared/adaml21e-3-vs-adam0/acc/ci}{[$-$75.4, $-$73.7]}
\pndef{e14d/frozen-cifar100-10t/uniform/shared/adaml21e-3-vs-adam0/acc/diff}{$-$74.5}
\pndef{e14d/frozen-cifar100-10t/uniform/shared/adaml21e-3-vs-adam0/acc/hw}{0.9}
\pndef{e14d/frozen-cifar100-10t/uniform/shared/adaml21e-3-vs-adam0/acc/n}{10}
\pndef{e14d/frozen-cifar100-10t/uniform/shared/adaml21e-3-vs-adam0/acc/p}{$<$0.001}
\pndef{e14d/frozen-cifar100-10t/uniform/shared/adaml21e-3-vs-adam0/acc/wins}{0/10}
\pndef{e14d/frozen-cifar100-10t/uniform/shared/adaml21e-3-vs-adam0/probe/ci}{[0.0, 0.0]}
\pndef{e14d/frozen-cifar100-10t/uniform/shared/adaml21e-3-vs-adam0/probe/diff}{0.0}
\pndef{e14d/frozen-cifar100-10t/uniform/shared/adaml21e-3-vs-adam0/probe/hw}{0.0}
\pndef{e14d/frozen-cifar100-10t/uniform/shared/adaml21e-3-vs-adam0/probe/n}{10}
\pndef{e14d/frozen-cifar100-10t/uniform/shared/adaml21e-3-vs-adam0/probe/p}{--}
\pndef{e14d/frozen-cifar100-10t/uniform/shared/adaml21e-3-vs-adam0/probe/wins}{0/10}
\pndef{e14d/frozen-cifar100-10t/uniform/shared/adaml21e-3-vs-adaml21e-4/acc/ci}{[$+$2.9, $+$4.9]}
\pndef{e14d/frozen-cifar100-10t/uniform/shared/adaml21e-3-vs-adaml21e-4/acc/diff}{$+$3.9}
\pndef{e14d/frozen-cifar100-10t/uniform/shared/adaml21e-3-vs-adaml21e-4/acc/hw}{1.0}
\pndef{e14d/frozen-cifar100-10t/uniform/shared/adaml21e-3-vs-adaml21e-4/acc/n}{10}
\pndef{e14d/frozen-cifar100-10t/uniform/shared/adaml21e-3-vs-adaml21e-4/acc/p}{$<$0.001}
\pndef{e14d/frozen-cifar100-10t/uniform/shared/adaml21e-3-vs-adaml21e-4/acc/wins}{10/10}
\pndef{e14d/frozen-cifar100-10t/uniform/shared/adaml21e-3-vs-adaml21e-4/probe/ci}{[0.0, 0.0]}
\pndef{e14d/frozen-cifar100-10t/uniform/shared/adaml21e-3-vs-adaml21e-4/probe/diff}{0.0}
\pndef{e14d/frozen-cifar100-10t/uniform/shared/adaml21e-3-vs-adaml21e-4/probe/hw}{0.0}
\pndef{e14d/frozen-cifar100-10t/uniform/shared/adaml21e-3-vs-adaml21e-4/probe/n}{10}
\pndef{e14d/frozen-cifar100-10t/uniform/shared/adaml21e-3-vs-adaml21e-4/probe/p}{--}
\pndef{e14d/frozen-cifar100-10t/uniform/shared/adaml21e-3-vs-adaml21e-4/probe/wins}{0/10}
\pndef{e14d/frozen-cifar100-10t/uniform/shared/adaml21e-3-vs-adaml21e-5/acc/ci}{[$+$5.0, $+$6.8]}
\pndef{e14d/frozen-cifar100-10t/uniform/shared/adaml21e-3-vs-adaml21e-5/acc/diff}{$+$5.9}
\pndef{e14d/frozen-cifar100-10t/uniform/shared/adaml21e-3-vs-adaml21e-5/acc/hw}{0.9}
\pndef{e14d/frozen-cifar100-10t/uniform/shared/adaml21e-3-vs-adaml21e-5/acc/n}{10}
\pndef{e14d/frozen-cifar100-10t/uniform/shared/adaml21e-3-vs-adaml21e-5/acc/p}{$<$0.001}
\pndef{e14d/frozen-cifar100-10t/uniform/shared/adaml21e-3-vs-adaml21e-5/acc/wins}{10/10}
\pndef{e14d/frozen-cifar100-10t/uniform/shared/adaml21e-3-vs-adaml21e-5/probe/ci}{[0.0, 0.0]}
\pndef{e14d/frozen-cifar100-10t/uniform/shared/adaml21e-3-vs-adaml21e-5/probe/diff}{0.0}
\pndef{e14d/frozen-cifar100-10t/uniform/shared/adaml21e-3-vs-adaml21e-5/probe/hw}{0.0}
\pndef{e14d/frozen-cifar100-10t/uniform/shared/adaml21e-3-vs-adaml21e-5/probe/n}{10}
\pndef{e14d/frozen-cifar100-10t/uniform/shared/adaml21e-3-vs-adaml21e-5/probe/p}{--}
\pndef{e14d/frozen-cifar100-10t/uniform/shared/adaml21e-3-vs-adaml21e-5/probe/wins}{0/10}
\pndef{e14d/frozen-cifar100-10t/uniform/shared/adaml21e-3-vs-adamw0.01/acc/ci}{[$-$75.4, $-$73.7]}
\pndef{e14d/frozen-cifar100-10t/uniform/shared/adaml21e-3-vs-adamw0.01/acc/diff}{$-$74.6}
\pndef{e14d/frozen-cifar100-10t/uniform/shared/adaml21e-3-vs-adamw0.01/acc/hw}{0.9}
\pndef{e14d/frozen-cifar100-10t/uniform/shared/adaml21e-3-vs-adamw0.01/acc/n}{10}
\pndef{e14d/frozen-cifar100-10t/uniform/shared/adaml21e-3-vs-adamw0.01/acc/p}{$<$0.001}
\pndef{e14d/frozen-cifar100-10t/uniform/shared/adaml21e-3-vs-adamw0.01/acc/wins}{0/10}
\pndef{e14d/frozen-cifar100-10t/uniform/shared/adaml21e-3-vs-adamw0.01/probe/ci}{[0.0, 0.0]}
\pndef{e14d/frozen-cifar100-10t/uniform/shared/adaml21e-3-vs-adamw0.01/probe/diff}{0.0}
\pndef{e14d/frozen-cifar100-10t/uniform/shared/adaml21e-3-vs-adamw0.01/probe/hw}{0.0}
\pndef{e14d/frozen-cifar100-10t/uniform/shared/adaml21e-3-vs-adamw0.01/probe/n}{10}
\pndef{e14d/frozen-cifar100-10t/uniform/shared/adaml21e-3-vs-adamw0.01/probe/p}{--}
\pndef{e14d/frozen-cifar100-10t/uniform/shared/adaml21e-3-vs-adamw0.01/probe/wins}{0/10}
\pndef{e14d/frozen-cifar100-10t/uniform/shared/adaml21e-3-vs-adamw0.05/acc/ci}{[$-$75.5, $-$73.7]}
\pndef{e14d/frozen-cifar100-10t/uniform/shared/adaml21e-3-vs-adamw0.05/acc/diff}{$-$74.6}
\pndef{e14d/frozen-cifar100-10t/uniform/shared/adaml21e-3-vs-adamw0.05/acc/hw}{0.9}
\pndef{e14d/frozen-cifar100-10t/uniform/shared/adaml21e-3-vs-adamw0.05/acc/n}{10}
\pndef{e14d/frozen-cifar100-10t/uniform/shared/adaml21e-3-vs-adamw0.05/acc/p}{$<$0.001}
\pndef{e14d/frozen-cifar100-10t/uniform/shared/adaml21e-3-vs-adamw0.05/acc/wins}{0/10}
\pndef{e14d/frozen-cifar100-10t/uniform/shared/adaml21e-3-vs-adamw0.05/probe/ci}{[0.0, 0.0]}
\pndef{e14d/frozen-cifar100-10t/uniform/shared/adaml21e-3-vs-adamw0.05/probe/diff}{0.0}
\pndef{e14d/frozen-cifar100-10t/uniform/shared/adaml21e-3-vs-adamw0.05/probe/hw}{0.0}
\pndef{e14d/frozen-cifar100-10t/uniform/shared/adaml21e-3-vs-adamw0.05/probe/n}{10}
\pndef{e14d/frozen-cifar100-10t/uniform/shared/adaml21e-3-vs-adamw0.05/probe/p}{--}
\pndef{e14d/frozen-cifar100-10t/uniform/shared/adaml21e-3-vs-adamw0.05/probe/wins}{0/10}
\pndef{e14d/frozen-cifar100-10t/uniform/shared/adaml21e-3-vs-adamw0.1/acc/ci}{[$-$75.5, $-$73.7]}
\pndef{e14d/frozen-cifar100-10t/uniform/shared/adaml21e-3-vs-adamw0.1/acc/diff}{$-$74.6}
\pndef{e14d/frozen-cifar100-10t/uniform/shared/adaml21e-3-vs-adamw0.1/acc/hw}{0.9}
\pndef{e14d/frozen-cifar100-10t/uniform/shared/adaml21e-3-vs-adamw0.1/acc/n}{10}
\pndef{e14d/frozen-cifar100-10t/uniform/shared/adaml21e-3-vs-adamw0.1/acc/p}{$<$0.001}
\pndef{e14d/frozen-cifar100-10t/uniform/shared/adaml21e-3-vs-adamw0.1/acc/wins}{0/10}
\pndef{e14d/frozen-cifar100-10t/uniform/shared/adaml21e-3-vs-adamw0.1/probe/ci}{[0.0, 0.0]}
\pndef{e14d/frozen-cifar100-10t/uniform/shared/adaml21e-3-vs-adamw0.1/probe/diff}{0.0}
\pndef{e14d/frozen-cifar100-10t/uniform/shared/adaml21e-3-vs-adamw0.1/probe/hw}{0.0}
\pndef{e14d/frozen-cifar100-10t/uniform/shared/adaml21e-3-vs-adamw0.1/probe/n}{10}
\pndef{e14d/frozen-cifar100-10t/uniform/shared/adaml21e-3-vs-adamw0.1/probe/p}{--}
\pndef{e14d/frozen-cifar100-10t/uniform/shared/adaml21e-3-vs-adamw0.1/probe/wins}{0/10}
\pndef{e14d/frozen-cifar100-10t/uniform/shared/adaml21e-3-vs-sgd1e-4/acc/ci}{[$-$75.1, $-$73.3]}
\pndef{e14d/frozen-cifar100-10t/uniform/shared/adaml21e-3-vs-sgd1e-4/acc/diff}{$-$74.2}
\pndef{e14d/frozen-cifar100-10t/uniform/shared/adaml21e-3-vs-sgd1e-4/acc/hw}{0.9}
\pndef{e14d/frozen-cifar100-10t/uniform/shared/adaml21e-3-vs-sgd1e-4/acc/n}{10}
\pndef{e14d/frozen-cifar100-10t/uniform/shared/adaml21e-3-vs-sgd1e-4/acc/p}{$<$0.001}
\pndef{e14d/frozen-cifar100-10t/uniform/shared/adaml21e-3-vs-sgd1e-4/acc/wins}{0/10}
\pndef{e14d/frozen-cifar100-10t/uniform/shared/adaml21e-3-vs-sgd1e-4/probe/ci}{[0.0, 0.0]}
\pndef{e14d/frozen-cifar100-10t/uniform/shared/adaml21e-3-vs-sgd1e-4/probe/diff}{0.0}
\pndef{e14d/frozen-cifar100-10t/uniform/shared/adaml21e-3-vs-sgd1e-4/probe/hw}{0.0}
\pndef{e14d/frozen-cifar100-10t/uniform/shared/adaml21e-3-vs-sgd1e-4/probe/n}{10}
\pndef{e14d/frozen-cifar100-10t/uniform/shared/adaml21e-3-vs-sgd1e-4/probe/p}{--}
\pndef{e14d/frozen-cifar100-10t/uniform/shared/adaml21e-3-vs-sgd1e-4/probe/wins}{0/10}
\pndef{e14d/frozen-cifar100-10t/uniform/shared/adaml21e-4-vs-adam0/acc/ci}{[$-$78.9, $-$78.0]}
\pndef{e14d/frozen-cifar100-10t/uniform/shared/adaml21e-4-vs-adam0/acc/diff}{$-$78.4}
\pndef{e14d/frozen-cifar100-10t/uniform/shared/adaml21e-4-vs-adam0/acc/hw}{0.5}
\pndef{e14d/frozen-cifar100-10t/uniform/shared/adaml21e-4-vs-adam0/acc/n}{10}
\pndef{e14d/frozen-cifar100-10t/uniform/shared/adaml21e-4-vs-adam0/acc/p}{$<$0.001}
\pndef{e14d/frozen-cifar100-10t/uniform/shared/adaml21e-4-vs-adam0/acc/wins}{0/10}
\pndef{e14d/frozen-cifar100-10t/uniform/shared/adaml21e-4-vs-adam0/probe/ci}{[0.0, 0.0]}
\pndef{e14d/frozen-cifar100-10t/uniform/shared/adaml21e-4-vs-adam0/probe/diff}{0.0}
\pndef{e14d/frozen-cifar100-10t/uniform/shared/adaml21e-4-vs-adam0/probe/hw}{0.0}
\pndef{e14d/frozen-cifar100-10t/uniform/shared/adaml21e-4-vs-adam0/probe/n}{10}
\pndef{e14d/frozen-cifar100-10t/uniform/shared/adaml21e-4-vs-adam0/probe/p}{--}
\pndef{e14d/frozen-cifar100-10t/uniform/shared/adaml21e-4-vs-adam0/probe/wins}{0/10}
\pndef{e14d/frozen-cifar100-10t/uniform/shared/adaml21e-4-vs-adaml21e-3/acc/ci}{[$-$4.9, $-$2.9]}
\pndef{e14d/frozen-cifar100-10t/uniform/shared/adaml21e-4-vs-adaml21e-3/acc/diff}{$-$3.9}
\pndef{e14d/frozen-cifar100-10t/uniform/shared/adaml21e-4-vs-adaml21e-3/acc/hw}{1.0}
\pndef{e14d/frozen-cifar100-10t/uniform/shared/adaml21e-4-vs-adaml21e-3/acc/n}{10}
\pndef{e14d/frozen-cifar100-10t/uniform/shared/adaml21e-4-vs-adaml21e-3/acc/p}{$<$0.001}
\pndef{e14d/frozen-cifar100-10t/uniform/shared/adaml21e-4-vs-adaml21e-3/acc/wins}{0/10}
\pndef{e14d/frozen-cifar100-10t/uniform/shared/adaml21e-4-vs-adaml21e-3/probe/ci}{[0.0, 0.0]}
\pndef{e14d/frozen-cifar100-10t/uniform/shared/adaml21e-4-vs-adaml21e-3/probe/diff}{0.0}
\pndef{e14d/frozen-cifar100-10t/uniform/shared/adaml21e-4-vs-adaml21e-3/probe/hw}{0.0}
\pndef{e14d/frozen-cifar100-10t/uniform/shared/adaml21e-4-vs-adaml21e-3/probe/n}{10}
\pndef{e14d/frozen-cifar100-10t/uniform/shared/adaml21e-4-vs-adaml21e-3/probe/p}{--}
\pndef{e14d/frozen-cifar100-10t/uniform/shared/adaml21e-4-vs-adaml21e-3/probe/wins}{0/10}
\pndef{e14d/frozen-cifar100-10t/uniform/shared/adaml21e-4-vs-adaml21e-5/acc/ci}{[$+$1.5, $+$2.5]}
\pndef{e14d/frozen-cifar100-10t/uniform/shared/adaml21e-4-vs-adaml21e-5/acc/diff}{$+$2.0}
\pndef{e14d/frozen-cifar100-10t/uniform/shared/adaml21e-4-vs-adaml21e-5/acc/hw}{0.5}
\pndef{e14d/frozen-cifar100-10t/uniform/shared/adaml21e-4-vs-adaml21e-5/acc/n}{10}
\pndef{e14d/frozen-cifar100-10t/uniform/shared/adaml21e-4-vs-adaml21e-5/acc/p}{$<$0.001}
\pndef{e14d/frozen-cifar100-10t/uniform/shared/adaml21e-4-vs-adaml21e-5/acc/wins}{10/10}
\pndef{e14d/frozen-cifar100-10t/uniform/shared/adaml21e-4-vs-adaml21e-5/probe/ci}{[0.0, 0.0]}
\pndef{e14d/frozen-cifar100-10t/uniform/shared/adaml21e-4-vs-adaml21e-5/probe/diff}{0.0}
\pndef{e14d/frozen-cifar100-10t/uniform/shared/adaml21e-4-vs-adaml21e-5/probe/hw}{0.0}
\pndef{e14d/frozen-cifar100-10t/uniform/shared/adaml21e-4-vs-adaml21e-5/probe/n}{10}
\pndef{e14d/frozen-cifar100-10t/uniform/shared/adaml21e-4-vs-adaml21e-5/probe/p}{--}
\pndef{e14d/frozen-cifar100-10t/uniform/shared/adaml21e-4-vs-adaml21e-5/probe/wins}{0/10}
\pndef{e14d/frozen-cifar100-10t/uniform/shared/adaml21e-4-vs-adamw0.01/acc/ci}{[$-$78.9, $-$78.0]}
\pndef{e14d/frozen-cifar100-10t/uniform/shared/adaml21e-4-vs-adamw0.01/acc/diff}{$-$78.5}
\pndef{e14d/frozen-cifar100-10t/uniform/shared/adaml21e-4-vs-adamw0.01/acc/hw}{0.5}
\pndef{e14d/frozen-cifar100-10t/uniform/shared/adaml21e-4-vs-adamw0.01/acc/n}{10}
\pndef{e14d/frozen-cifar100-10t/uniform/shared/adaml21e-4-vs-adamw0.01/acc/p}{$<$0.001}
\pndef{e14d/frozen-cifar100-10t/uniform/shared/adaml21e-4-vs-adamw0.01/acc/wins}{0/10}
\pndef{e14d/frozen-cifar100-10t/uniform/shared/adaml21e-4-vs-adamw0.01/probe/ci}{[0.0, 0.0]}
\pndef{e14d/frozen-cifar100-10t/uniform/shared/adaml21e-4-vs-adamw0.01/probe/diff}{0.0}
\pndef{e14d/frozen-cifar100-10t/uniform/shared/adaml21e-4-vs-adamw0.01/probe/hw}{0.0}
\pndef{e14d/frozen-cifar100-10t/uniform/shared/adaml21e-4-vs-adamw0.01/probe/n}{10}
\pndef{e14d/frozen-cifar100-10t/uniform/shared/adaml21e-4-vs-adamw0.01/probe/p}{--}
\pndef{e14d/frozen-cifar100-10t/uniform/shared/adaml21e-4-vs-adamw0.01/probe/wins}{0/10}
\pndef{e14d/frozen-cifar100-10t/uniform/shared/adaml21e-4-vs-adamw0.05/acc/ci}{[$-$79.0, $-$78.0]}
\pndef{e14d/frozen-cifar100-10t/uniform/shared/adaml21e-4-vs-adamw0.05/acc/diff}{$-$78.5}
\pndef{e14d/frozen-cifar100-10t/uniform/shared/adaml21e-4-vs-adamw0.05/acc/hw}{0.5}
\pndef{e14d/frozen-cifar100-10t/uniform/shared/adaml21e-4-vs-adamw0.05/acc/n}{10}
\pndef{e14d/frozen-cifar100-10t/uniform/shared/adaml21e-4-vs-adamw0.05/acc/p}{$<$0.001}
\pndef{e14d/frozen-cifar100-10t/uniform/shared/adaml21e-4-vs-adamw0.05/acc/wins}{0/10}
\pndef{e14d/frozen-cifar100-10t/uniform/shared/adaml21e-4-vs-adamw0.05/probe/ci}{[0.0, 0.0]}
\pndef{e14d/frozen-cifar100-10t/uniform/shared/adaml21e-4-vs-adamw0.05/probe/diff}{0.0}
\pndef{e14d/frozen-cifar100-10t/uniform/shared/adaml21e-4-vs-adamw0.05/probe/hw}{0.0}
\pndef{e14d/frozen-cifar100-10t/uniform/shared/adaml21e-4-vs-adamw0.05/probe/n}{10}
\pndef{e14d/frozen-cifar100-10t/uniform/shared/adaml21e-4-vs-adamw0.05/probe/p}{--}
\pndef{e14d/frozen-cifar100-10t/uniform/shared/adaml21e-4-vs-adamw0.05/probe/wins}{0/10}
\pndef{e14d/frozen-cifar100-10t/uniform/shared/adaml21e-4-vs-adamw0.1/acc/ci}{[$-$79.0, $-$78.0]}
\pndef{e14d/frozen-cifar100-10t/uniform/shared/adaml21e-4-vs-adamw0.1/acc/diff}{$-$78.5}
\pndef{e14d/frozen-cifar100-10t/uniform/shared/adaml21e-4-vs-adamw0.1/acc/hw}{0.5}
\pndef{e14d/frozen-cifar100-10t/uniform/shared/adaml21e-4-vs-adamw0.1/acc/n}{10}
\pndef{e14d/frozen-cifar100-10t/uniform/shared/adaml21e-4-vs-adamw0.1/acc/p}{$<$0.001}
\pndef{e14d/frozen-cifar100-10t/uniform/shared/adaml21e-4-vs-adamw0.1/acc/wins}{0/10}
\pndef{e14d/frozen-cifar100-10t/uniform/shared/adaml21e-4-vs-adamw0.1/probe/ci}{[0.0, 0.0]}
\pndef{e14d/frozen-cifar100-10t/uniform/shared/adaml21e-4-vs-adamw0.1/probe/diff}{0.0}
\pndef{e14d/frozen-cifar100-10t/uniform/shared/adaml21e-4-vs-adamw0.1/probe/hw}{0.0}
\pndef{e14d/frozen-cifar100-10t/uniform/shared/adaml21e-4-vs-adamw0.1/probe/n}{10}
\pndef{e14d/frozen-cifar100-10t/uniform/shared/adaml21e-4-vs-adamw0.1/probe/p}{--}
\pndef{e14d/frozen-cifar100-10t/uniform/shared/adaml21e-4-vs-adamw0.1/probe/wins}{0/10}
\pndef{e14d/frozen-cifar100-10t/uniform/shared/adaml21e-4-vs-sgd1e-4/acc/ci}{[$-$78.6, $-$77.7]}
\pndef{e14d/frozen-cifar100-10t/uniform/shared/adaml21e-4-vs-sgd1e-4/acc/diff}{$-$78.1}
\pndef{e14d/frozen-cifar100-10t/uniform/shared/adaml21e-4-vs-sgd1e-4/acc/hw}{0.4}
\pndef{e14d/frozen-cifar100-10t/uniform/shared/adaml21e-4-vs-sgd1e-4/acc/n}{10}
\pndef{e14d/frozen-cifar100-10t/uniform/shared/adaml21e-4-vs-sgd1e-4/acc/p}{$<$0.001}
\pndef{e14d/frozen-cifar100-10t/uniform/shared/adaml21e-4-vs-sgd1e-4/acc/wins}{0/10}
\pndef{e14d/frozen-cifar100-10t/uniform/shared/adaml21e-4-vs-sgd1e-4/probe/ci}{[0.0, 0.0]}
\pndef{e14d/frozen-cifar100-10t/uniform/shared/adaml21e-4-vs-sgd1e-4/probe/diff}{0.0}
\pndef{e14d/frozen-cifar100-10t/uniform/shared/adaml21e-4-vs-sgd1e-4/probe/hw}{0.0}
\pndef{e14d/frozen-cifar100-10t/uniform/shared/adaml21e-4-vs-sgd1e-4/probe/n}{10}
\pndef{e14d/frozen-cifar100-10t/uniform/shared/adaml21e-4-vs-sgd1e-4/probe/p}{--}
\pndef{e14d/frozen-cifar100-10t/uniform/shared/adaml21e-4-vs-sgd1e-4/probe/wins}{0/10}
\pndef{e14d/frozen-cifar100-10t/uniform/shared/adaml21e-5-vs-adam0/acc/ci}{[$-$80.8, $-$80.1]}
\pndef{e14d/frozen-cifar100-10t/uniform/shared/adaml21e-5-vs-adam0/acc/diff}{$-$80.5}
\pndef{e14d/frozen-cifar100-10t/uniform/shared/adaml21e-5-vs-adam0/acc/hw}{0.3}
\pndef{e14d/frozen-cifar100-10t/uniform/shared/adaml21e-5-vs-adam0/acc/n}{10}
\pndef{e14d/frozen-cifar100-10t/uniform/shared/adaml21e-5-vs-adam0/acc/p}{$<$0.001}
\pndef{e14d/frozen-cifar100-10t/uniform/shared/adaml21e-5-vs-adam0/acc/wins}{0/10}
\pndef{e14d/frozen-cifar100-10t/uniform/shared/adaml21e-5-vs-adam0/probe/ci}{[0.0, 0.0]}
\pndef{e14d/frozen-cifar100-10t/uniform/shared/adaml21e-5-vs-adam0/probe/diff}{0.0}
\pndef{e14d/frozen-cifar100-10t/uniform/shared/adaml21e-5-vs-adam0/probe/hw}{0.0}
\pndef{e14d/frozen-cifar100-10t/uniform/shared/adaml21e-5-vs-adam0/probe/n}{10}
\pndef{e14d/frozen-cifar100-10t/uniform/shared/adaml21e-5-vs-adam0/probe/p}{--}
\pndef{e14d/frozen-cifar100-10t/uniform/shared/adaml21e-5-vs-adam0/probe/wins}{0/10}
\pndef{e14d/frozen-cifar100-10t/uniform/shared/adaml21e-5-vs-adaml21e-3/acc/ci}{[$-$6.8, $-$5.0]}
\pndef{e14d/frozen-cifar100-10t/uniform/shared/adaml21e-5-vs-adaml21e-3/acc/diff}{$-$5.9}
\pndef{e14d/frozen-cifar100-10t/uniform/shared/adaml21e-5-vs-adaml21e-3/acc/hw}{0.9}
\pndef{e14d/frozen-cifar100-10t/uniform/shared/adaml21e-5-vs-adaml21e-3/acc/n}{10}
\pndef{e14d/frozen-cifar100-10t/uniform/shared/adaml21e-5-vs-adaml21e-3/acc/p}{$<$0.001}
\pndef{e14d/frozen-cifar100-10t/uniform/shared/adaml21e-5-vs-adaml21e-3/acc/wins}{0/10}
\pndef{e14d/frozen-cifar100-10t/uniform/shared/adaml21e-5-vs-adaml21e-3/probe/ci}{[0.0, 0.0]}
\pndef{e14d/frozen-cifar100-10t/uniform/shared/adaml21e-5-vs-adaml21e-3/probe/diff}{0.0}
\pndef{e14d/frozen-cifar100-10t/uniform/shared/adaml21e-5-vs-adaml21e-3/probe/hw}{0.0}
\pndef{e14d/frozen-cifar100-10t/uniform/shared/adaml21e-5-vs-adaml21e-3/probe/n}{10}
\pndef{e14d/frozen-cifar100-10t/uniform/shared/adaml21e-5-vs-adaml21e-3/probe/p}{--}
\pndef{e14d/frozen-cifar100-10t/uniform/shared/adaml21e-5-vs-adaml21e-3/probe/wins}{0/10}
\pndef{e14d/frozen-cifar100-10t/uniform/shared/adaml21e-5-vs-adaml21e-4/acc/ci}{[$-$2.5, $-$1.5]}
\pndef{e14d/frozen-cifar100-10t/uniform/shared/adaml21e-5-vs-adaml21e-4/acc/diff}{$-$2.0}
\pndef{e14d/frozen-cifar100-10t/uniform/shared/adaml21e-5-vs-adaml21e-4/acc/hw}{0.5}
\pndef{e14d/frozen-cifar100-10t/uniform/shared/adaml21e-5-vs-adaml21e-4/acc/n}{10}
\pndef{e14d/frozen-cifar100-10t/uniform/shared/adaml21e-5-vs-adaml21e-4/acc/p}{$<$0.001}
\pndef{e14d/frozen-cifar100-10t/uniform/shared/adaml21e-5-vs-adaml21e-4/acc/wins}{0/10}
\pndef{e14d/frozen-cifar100-10t/uniform/shared/adaml21e-5-vs-adaml21e-4/probe/ci}{[0.0, 0.0]}
\pndef{e14d/frozen-cifar100-10t/uniform/shared/adaml21e-5-vs-adaml21e-4/probe/diff}{0.0}
\pndef{e14d/frozen-cifar100-10t/uniform/shared/adaml21e-5-vs-adaml21e-4/probe/hw}{0.0}
\pndef{e14d/frozen-cifar100-10t/uniform/shared/adaml21e-5-vs-adaml21e-4/probe/n}{10}
\pndef{e14d/frozen-cifar100-10t/uniform/shared/adaml21e-5-vs-adaml21e-4/probe/p}{--}
\pndef{e14d/frozen-cifar100-10t/uniform/shared/adaml21e-5-vs-adaml21e-4/probe/wins}{0/10}
\pndef{e14d/frozen-cifar100-10t/uniform/shared/adaml21e-5-vs-adamw0.01/acc/ci}{[$-$80.8, $-$80.1]}
\pndef{e14d/frozen-cifar100-10t/uniform/shared/adaml21e-5-vs-adamw0.01/acc/diff}{$-$80.5}
\pndef{e14d/frozen-cifar100-10t/uniform/shared/adaml21e-5-vs-adamw0.01/acc/hw}{0.3}
\pndef{e14d/frozen-cifar100-10t/uniform/shared/adaml21e-5-vs-adamw0.01/acc/n}{10}
\pndef{e14d/frozen-cifar100-10t/uniform/shared/adaml21e-5-vs-adamw0.01/acc/p}{$<$0.001}
\pndef{e14d/frozen-cifar100-10t/uniform/shared/adaml21e-5-vs-adamw0.01/acc/wins}{0/10}
\pndef{e14d/frozen-cifar100-10t/uniform/shared/adaml21e-5-vs-adamw0.01/probe/ci}{[0.0, 0.0]}
\pndef{e14d/frozen-cifar100-10t/uniform/shared/adaml21e-5-vs-adamw0.01/probe/diff}{0.0}
\pndef{e14d/frozen-cifar100-10t/uniform/shared/adaml21e-5-vs-adamw0.01/probe/hw}{0.0}
\pndef{e14d/frozen-cifar100-10t/uniform/shared/adaml21e-5-vs-adamw0.01/probe/n}{10}
\pndef{e14d/frozen-cifar100-10t/uniform/shared/adaml21e-5-vs-adamw0.01/probe/p}{--}
\pndef{e14d/frozen-cifar100-10t/uniform/shared/adaml21e-5-vs-adamw0.01/probe/wins}{0/10}
\pndef{e14d/frozen-cifar100-10t/uniform/shared/adaml21e-5-vs-adamw0.05/acc/ci}{[$-$80.8, $-$80.2]}
\pndef{e14d/frozen-cifar100-10t/uniform/shared/adaml21e-5-vs-adamw0.05/acc/diff}{$-$80.5}
\pndef{e14d/frozen-cifar100-10t/uniform/shared/adaml21e-5-vs-adamw0.05/acc/hw}{0.3}
\pndef{e14d/frozen-cifar100-10t/uniform/shared/adaml21e-5-vs-adamw0.05/acc/n}{10}
\pndef{e14d/frozen-cifar100-10t/uniform/shared/adaml21e-5-vs-adamw0.05/acc/p}{$<$0.001}
\pndef{e14d/frozen-cifar100-10t/uniform/shared/adaml21e-5-vs-adamw0.05/acc/wins}{0/10}
\pndef{e14d/frozen-cifar100-10t/uniform/shared/adaml21e-5-vs-adamw0.05/probe/ci}{[0.0, 0.0]}
\pndef{e14d/frozen-cifar100-10t/uniform/shared/adaml21e-5-vs-adamw0.05/probe/diff}{0.0}
\pndef{e14d/frozen-cifar100-10t/uniform/shared/adaml21e-5-vs-adamw0.05/probe/hw}{0.0}
\pndef{e14d/frozen-cifar100-10t/uniform/shared/adaml21e-5-vs-adamw0.05/probe/n}{10}
\pndef{e14d/frozen-cifar100-10t/uniform/shared/adaml21e-5-vs-adamw0.05/probe/p}{--}
\pndef{e14d/frozen-cifar100-10t/uniform/shared/adaml21e-5-vs-adamw0.05/probe/wins}{0/10}
\pndef{e14d/frozen-cifar100-10t/uniform/shared/adaml21e-5-vs-adamw0.1/acc/ci}{[$-$80.8, $-$80.2]}
\pndef{e14d/frozen-cifar100-10t/uniform/shared/adaml21e-5-vs-adamw0.1/acc/diff}{$-$80.5}
\pndef{e14d/frozen-cifar100-10t/uniform/shared/adaml21e-5-vs-adamw0.1/acc/hw}{0.3}
\pndef{e14d/frozen-cifar100-10t/uniform/shared/adaml21e-5-vs-adamw0.1/acc/n}{10}
\pndef{e14d/frozen-cifar100-10t/uniform/shared/adaml21e-5-vs-adamw0.1/acc/p}{$<$0.001}
\pndef{e14d/frozen-cifar100-10t/uniform/shared/adaml21e-5-vs-adamw0.1/acc/wins}{0/10}
\pndef{e14d/frozen-cifar100-10t/uniform/shared/adaml21e-5-vs-adamw0.1/probe/ci}{[0.0, 0.0]}
\pndef{e14d/frozen-cifar100-10t/uniform/shared/adaml21e-5-vs-adamw0.1/probe/diff}{0.0}
\pndef{e14d/frozen-cifar100-10t/uniform/shared/adaml21e-5-vs-adamw0.1/probe/hw}{0.0}
\pndef{e14d/frozen-cifar100-10t/uniform/shared/adaml21e-5-vs-adamw0.1/probe/n}{10}
\pndef{e14d/frozen-cifar100-10t/uniform/shared/adaml21e-5-vs-adamw0.1/probe/p}{--}
\pndef{e14d/frozen-cifar100-10t/uniform/shared/adaml21e-5-vs-adamw0.1/probe/wins}{0/10}
\pndef{e14d/frozen-cifar100-10t/uniform/shared/adaml21e-5-vs-sgd1e-4/acc/ci}{[$-$80.5, $-$79.8]}
\pndef{e14d/frozen-cifar100-10t/uniform/shared/adaml21e-5-vs-sgd1e-4/acc/diff}{$-$80.2}
\pndef{e14d/frozen-cifar100-10t/uniform/shared/adaml21e-5-vs-sgd1e-4/acc/hw}{0.3}
\pndef{e14d/frozen-cifar100-10t/uniform/shared/adaml21e-5-vs-sgd1e-4/acc/n}{10}
\pndef{e14d/frozen-cifar100-10t/uniform/shared/adaml21e-5-vs-sgd1e-4/acc/p}{$<$0.001}
\pndef{e14d/frozen-cifar100-10t/uniform/shared/adaml21e-5-vs-sgd1e-4/acc/wins}{0/10}
\pndef{e14d/frozen-cifar100-10t/uniform/shared/adaml21e-5-vs-sgd1e-4/probe/ci}{[0.0, 0.0]}
\pndef{e14d/frozen-cifar100-10t/uniform/shared/adaml21e-5-vs-sgd1e-4/probe/diff}{0.0}
\pndef{e14d/frozen-cifar100-10t/uniform/shared/adaml21e-5-vs-sgd1e-4/probe/hw}{0.0}
\pndef{e14d/frozen-cifar100-10t/uniform/shared/adaml21e-5-vs-sgd1e-4/probe/n}{10}
\pndef{e14d/frozen-cifar100-10t/uniform/shared/adaml21e-5-vs-sgd1e-4/probe/p}{--}
\pndef{e14d/frozen-cifar100-10t/uniform/shared/adaml21e-5-vs-sgd1e-4/probe/wins}{0/10}
\pndef{e14d/frozen-cifar100-10t/uniform/shared/adamw0.01-vs-adam0/acc/ci}{[0.0, 0.0]}
\pndef{e14d/frozen-cifar100-10t/uniform/shared/adamw0.01-vs-adam0/acc/diff}{0.0}
\pndef{e14d/frozen-cifar100-10t/uniform/shared/adamw0.01-vs-adam0/acc/hw}{0.0}
\pndef{e14d/frozen-cifar100-10t/uniform/shared/adamw0.01-vs-adam0/acc/n}{10}
\pndef{e14d/frozen-cifar100-10t/uniform/shared/adamw0.01-vs-adam0/acc/p}{0.095}
\pndef{e14d/frozen-cifar100-10t/uniform/shared/adamw0.01-vs-adam0/acc/wins}{7/10}
\pndef{e14d/frozen-cifar100-10t/uniform/shared/adamw0.01-vs-adam0/probe/ci}{[0.0, 0.0]}
\pndef{e14d/frozen-cifar100-10t/uniform/shared/adamw0.01-vs-adam0/probe/diff}{0.0}
\pndef{e14d/frozen-cifar100-10t/uniform/shared/adamw0.01-vs-adam0/probe/hw}{0.0}
\pndef{e14d/frozen-cifar100-10t/uniform/shared/adamw0.01-vs-adam0/probe/n}{10}
\pndef{e14d/frozen-cifar100-10t/uniform/shared/adamw0.01-vs-adam0/probe/p}{--}
\pndef{e14d/frozen-cifar100-10t/uniform/shared/adamw0.01-vs-adam0/probe/wins}{0/10}
\pndef{e14d/frozen-cifar100-10t/uniform/shared/adamw0.01-vs-adaml21e-3/acc/ci}{[$+$73.7, $+$75.4]}
\pndef{e14d/frozen-cifar100-10t/uniform/shared/adamw0.01-vs-adaml21e-3/acc/diff}{$+$74.6}
\pndef{e14d/frozen-cifar100-10t/uniform/shared/adamw0.01-vs-adaml21e-3/acc/hw}{0.9}
\pndef{e14d/frozen-cifar100-10t/uniform/shared/adamw0.01-vs-adaml21e-3/acc/n}{10}
\pndef{e14d/frozen-cifar100-10t/uniform/shared/adamw0.01-vs-adaml21e-3/acc/p}{$<$0.001}
\pndef{e14d/frozen-cifar100-10t/uniform/shared/adamw0.01-vs-adaml21e-3/acc/wins}{10/10}
\pndef{e14d/frozen-cifar100-10t/uniform/shared/adamw0.01-vs-adaml21e-3/probe/ci}{[0.0, 0.0]}
\pndef{e14d/frozen-cifar100-10t/uniform/shared/adamw0.01-vs-adaml21e-3/probe/diff}{0.0}
\pndef{e14d/frozen-cifar100-10t/uniform/shared/adamw0.01-vs-adaml21e-3/probe/hw}{0.0}
\pndef{e14d/frozen-cifar100-10t/uniform/shared/adamw0.01-vs-adaml21e-3/probe/n}{10}
\pndef{e14d/frozen-cifar100-10t/uniform/shared/adamw0.01-vs-adaml21e-3/probe/p}{--}
\pndef{e14d/frozen-cifar100-10t/uniform/shared/adamw0.01-vs-adaml21e-3/probe/wins}{0/10}
\pndef{e14d/frozen-cifar100-10t/uniform/shared/adamw0.01-vs-adaml21e-4/acc/ci}{[$+$78.0, $+$78.9]}
\pndef{e14d/frozen-cifar100-10t/uniform/shared/adamw0.01-vs-adaml21e-4/acc/diff}{$+$78.5}
\pndef{e14d/frozen-cifar100-10t/uniform/shared/adamw0.01-vs-adaml21e-4/acc/hw}{0.5}
\pndef{e14d/frozen-cifar100-10t/uniform/shared/adamw0.01-vs-adaml21e-4/acc/n}{10}
\pndef{e14d/frozen-cifar100-10t/uniform/shared/adamw0.01-vs-adaml21e-4/acc/p}{$<$0.001}
\pndef{e14d/frozen-cifar100-10t/uniform/shared/adamw0.01-vs-adaml21e-4/acc/wins}{10/10}
\pndef{e14d/frozen-cifar100-10t/uniform/shared/adamw0.01-vs-adaml21e-4/probe/ci}{[0.0, 0.0]}
\pndef{e14d/frozen-cifar100-10t/uniform/shared/adamw0.01-vs-adaml21e-4/probe/diff}{0.0}
\pndef{e14d/frozen-cifar100-10t/uniform/shared/adamw0.01-vs-adaml21e-4/probe/hw}{0.0}
\pndef{e14d/frozen-cifar100-10t/uniform/shared/adamw0.01-vs-adaml21e-4/probe/n}{10}
\pndef{e14d/frozen-cifar100-10t/uniform/shared/adamw0.01-vs-adaml21e-4/probe/p}{--}
\pndef{e14d/frozen-cifar100-10t/uniform/shared/adamw0.01-vs-adaml21e-4/probe/wins}{0/10}
\pndef{e14d/frozen-cifar100-10t/uniform/shared/adamw0.01-vs-adaml21e-5/acc/ci}{[$+$80.1, $+$80.8]}
\pndef{e14d/frozen-cifar100-10t/uniform/shared/adamw0.01-vs-adaml21e-5/acc/diff}{$+$80.5}
\pndef{e14d/frozen-cifar100-10t/uniform/shared/adamw0.01-vs-adaml21e-5/acc/hw}{0.3}
\pndef{e14d/frozen-cifar100-10t/uniform/shared/adamw0.01-vs-adaml21e-5/acc/n}{10}
\pndef{e14d/frozen-cifar100-10t/uniform/shared/adamw0.01-vs-adaml21e-5/acc/p}{$<$0.001}
\pndef{e14d/frozen-cifar100-10t/uniform/shared/adamw0.01-vs-adaml21e-5/acc/wins}{10/10}
\pndef{e14d/frozen-cifar100-10t/uniform/shared/adamw0.01-vs-adaml21e-5/probe/ci}{[0.0, 0.0]}
\pndef{e14d/frozen-cifar100-10t/uniform/shared/adamw0.01-vs-adaml21e-5/probe/diff}{0.0}
\pndef{e14d/frozen-cifar100-10t/uniform/shared/adamw0.01-vs-adaml21e-5/probe/hw}{0.0}
\pndef{e14d/frozen-cifar100-10t/uniform/shared/adamw0.01-vs-adaml21e-5/probe/n}{10}
\pndef{e14d/frozen-cifar100-10t/uniform/shared/adamw0.01-vs-adaml21e-5/probe/p}{--}
\pndef{e14d/frozen-cifar100-10t/uniform/shared/adamw0.01-vs-adaml21e-5/probe/wins}{0/10}
\pndef{e14d/frozen-cifar100-10t/uniform/shared/adamw0.01-vs-adamw0.05/acc/ci}{[0.0, 0.0]}
\pndef{e14d/frozen-cifar100-10t/uniform/shared/adamw0.01-vs-adamw0.05/acc/diff}{0.0}
\pndef{e14d/frozen-cifar100-10t/uniform/shared/adamw0.01-vs-adamw0.05/acc/hw}{0.0}
\pndef{e14d/frozen-cifar100-10t/uniform/shared/adamw0.01-vs-adamw0.05/acc/n}{10}
\pndef{e14d/frozen-cifar100-10t/uniform/shared/adamw0.01-vs-adamw0.05/acc/p}{0.025}
\pndef{e14d/frozen-cifar100-10t/uniform/shared/adamw0.01-vs-adamw0.05/acc/wins}{3/10}
\pndef{e14d/frozen-cifar100-10t/uniform/shared/adamw0.01-vs-adamw0.05/probe/ci}{[0.0, 0.0]}
\pndef{e14d/frozen-cifar100-10t/uniform/shared/adamw0.01-vs-adamw0.05/probe/diff}{0.0}
\pndef{e14d/frozen-cifar100-10t/uniform/shared/adamw0.01-vs-adamw0.05/probe/hw}{0.0}
\pndef{e14d/frozen-cifar100-10t/uniform/shared/adamw0.01-vs-adamw0.05/probe/n}{10}
\pndef{e14d/frozen-cifar100-10t/uniform/shared/adamw0.01-vs-adamw0.05/probe/p}{--}
\pndef{e14d/frozen-cifar100-10t/uniform/shared/adamw0.01-vs-adamw0.05/probe/wins}{0/10}
\pndef{e14d/frozen-cifar100-10t/uniform/shared/adamw0.01-vs-adamw0.1/acc/ci}{[$-$0.1, 0.0]}
\pndef{e14d/frozen-cifar100-10t/uniform/shared/adamw0.01-vs-adamw0.1/acc/diff}{0.0}
\pndef{e14d/frozen-cifar100-10t/uniform/shared/adamw0.01-vs-adamw0.1/acc/hw}{0.0}
\pndef{e14d/frozen-cifar100-10t/uniform/shared/adamw0.01-vs-adamw0.1/acc/n}{10}
\pndef{e14d/frozen-cifar100-10t/uniform/shared/adamw0.01-vs-adamw0.1/acc/p}{0.009}
\pndef{e14d/frozen-cifar100-10t/uniform/shared/adamw0.01-vs-adamw0.1/acc/wins}{1/10}
\pndef{e14d/frozen-cifar100-10t/uniform/shared/adamw0.01-vs-adamw0.1/probe/ci}{[0.0, 0.0]}
\pndef{e14d/frozen-cifar100-10t/uniform/shared/adamw0.01-vs-adamw0.1/probe/diff}{0.0}
\pndef{e14d/frozen-cifar100-10t/uniform/shared/adamw0.01-vs-adamw0.1/probe/hw}{0.0}
\pndef{e14d/frozen-cifar100-10t/uniform/shared/adamw0.01-vs-adamw0.1/probe/n}{10}
\pndef{e14d/frozen-cifar100-10t/uniform/shared/adamw0.01-vs-adamw0.1/probe/p}{--}
\pndef{e14d/frozen-cifar100-10t/uniform/shared/adamw0.01-vs-adamw0.1/probe/wins}{0/10}
\pndef{e14d/frozen-cifar100-10t/uniform/shared/adamw0.01-vs-sgd1e-4/acc/ci}{[$+$0.2, $+$0.4]}
\pndef{e14d/frozen-cifar100-10t/uniform/shared/adamw0.01-vs-sgd1e-4/acc/diff}{$+$0.3}
\pndef{e14d/frozen-cifar100-10t/uniform/shared/adamw0.01-vs-sgd1e-4/acc/hw}{0.1}
\pndef{e14d/frozen-cifar100-10t/uniform/shared/adamw0.01-vs-sgd1e-4/acc/n}{10}
\pndef{e14d/frozen-cifar100-10t/uniform/shared/adamw0.01-vs-sgd1e-4/acc/p}{$<$0.001}
\pndef{e14d/frozen-cifar100-10t/uniform/shared/adamw0.01-vs-sgd1e-4/acc/wins}{10/10}
\pndef{e14d/frozen-cifar100-10t/uniform/shared/adamw0.01-vs-sgd1e-4/probe/ci}{[0.0, 0.0]}
\pndef{e14d/frozen-cifar100-10t/uniform/shared/adamw0.01-vs-sgd1e-4/probe/diff}{0.0}
\pndef{e14d/frozen-cifar100-10t/uniform/shared/adamw0.01-vs-sgd1e-4/probe/hw}{0.0}
\pndef{e14d/frozen-cifar100-10t/uniform/shared/adamw0.01-vs-sgd1e-4/probe/n}{10}
\pndef{e14d/frozen-cifar100-10t/uniform/shared/adamw0.01-vs-sgd1e-4/probe/p}{--}
\pndef{e14d/frozen-cifar100-10t/uniform/shared/adamw0.01-vs-sgd1e-4/probe/wins}{0/10}
\pndef{e14d/frozen-cifar100-10t/uniform/shared/adamw0.05-vs-adam0/acc/ci}{[0.0, $+$0.1]}
\pndef{e14d/frozen-cifar100-10t/uniform/shared/adamw0.05-vs-adam0/acc/diff}{0.0}
\pndef{e14d/frozen-cifar100-10t/uniform/shared/adamw0.05-vs-adam0/acc/hw}{0.0}
\pndef{e14d/frozen-cifar100-10t/uniform/shared/adamw0.05-vs-adam0/acc/n}{10}
\pndef{e14d/frozen-cifar100-10t/uniform/shared/adamw0.05-vs-adam0/acc/p}{0.010}
\pndef{e14d/frozen-cifar100-10t/uniform/shared/adamw0.05-vs-adam0/acc/wins}{8/10}
\pndef{e14d/frozen-cifar100-10t/uniform/shared/adamw0.05-vs-adam0/probe/ci}{[0.0, 0.0]}
\pndef{e14d/frozen-cifar100-10t/uniform/shared/adamw0.05-vs-adam0/probe/diff}{0.0}
\pndef{e14d/frozen-cifar100-10t/uniform/shared/adamw0.05-vs-adam0/probe/hw}{0.0}
\pndef{e14d/frozen-cifar100-10t/uniform/shared/adamw0.05-vs-adam0/probe/n}{10}
\pndef{e14d/frozen-cifar100-10t/uniform/shared/adamw0.05-vs-adam0/probe/p}{--}
\pndef{e14d/frozen-cifar100-10t/uniform/shared/adamw0.05-vs-adam0/probe/wins}{0/10}
\pndef{e14d/frozen-cifar100-10t/uniform/shared/adamw0.05-vs-adaml21e-3/acc/ci}{[$+$73.7, $+$75.5]}
\pndef{e14d/frozen-cifar100-10t/uniform/shared/adamw0.05-vs-adaml21e-3/acc/diff}{$+$74.6}
\pndef{e14d/frozen-cifar100-10t/uniform/shared/adamw0.05-vs-adaml21e-3/acc/hw}{0.9}
\pndef{e14d/frozen-cifar100-10t/uniform/shared/adamw0.05-vs-adaml21e-3/acc/n}{10}
\pndef{e14d/frozen-cifar100-10t/uniform/shared/adamw0.05-vs-adaml21e-3/acc/p}{$<$0.001}
\pndef{e14d/frozen-cifar100-10t/uniform/shared/adamw0.05-vs-adaml21e-3/acc/wins}{10/10}
\pndef{e14d/frozen-cifar100-10t/uniform/shared/adamw0.05-vs-adaml21e-3/probe/ci}{[0.0, 0.0]}
\pndef{e14d/frozen-cifar100-10t/uniform/shared/adamw0.05-vs-adaml21e-3/probe/diff}{0.0}
\pndef{e14d/frozen-cifar100-10t/uniform/shared/adamw0.05-vs-adaml21e-3/probe/hw}{0.0}
\pndef{e14d/frozen-cifar100-10t/uniform/shared/adamw0.05-vs-adaml21e-3/probe/n}{10}
\pndef{e14d/frozen-cifar100-10t/uniform/shared/adamw0.05-vs-adaml21e-3/probe/p}{--}
\pndef{e14d/frozen-cifar100-10t/uniform/shared/adamw0.05-vs-adaml21e-3/probe/wins}{0/10}
\pndef{e14d/frozen-cifar100-10t/uniform/shared/adamw0.05-vs-adaml21e-4/acc/ci}{[$+$78.0, $+$79.0]}
\pndef{e14d/frozen-cifar100-10t/uniform/shared/adamw0.05-vs-adaml21e-4/acc/diff}{$+$78.5}
\pndef{e14d/frozen-cifar100-10t/uniform/shared/adamw0.05-vs-adaml21e-4/acc/hw}{0.5}
\pndef{e14d/frozen-cifar100-10t/uniform/shared/adamw0.05-vs-adaml21e-4/acc/n}{10}
\pndef{e14d/frozen-cifar100-10t/uniform/shared/adamw0.05-vs-adaml21e-4/acc/p}{$<$0.001}
\pndef{e14d/frozen-cifar100-10t/uniform/shared/adamw0.05-vs-adaml21e-4/acc/wins}{10/10}
\pndef{e14d/frozen-cifar100-10t/uniform/shared/adamw0.05-vs-adaml21e-4/probe/ci}{[0.0, 0.0]}
\pndef{e14d/frozen-cifar100-10t/uniform/shared/adamw0.05-vs-adaml21e-4/probe/diff}{0.0}
\pndef{e14d/frozen-cifar100-10t/uniform/shared/adamw0.05-vs-adaml21e-4/probe/hw}{0.0}
\pndef{e14d/frozen-cifar100-10t/uniform/shared/adamw0.05-vs-adaml21e-4/probe/n}{10}
\pndef{e14d/frozen-cifar100-10t/uniform/shared/adamw0.05-vs-adaml21e-4/probe/p}{--}
\pndef{e14d/frozen-cifar100-10t/uniform/shared/adamw0.05-vs-adaml21e-4/probe/wins}{0/10}
\pndef{e14d/frozen-cifar100-10t/uniform/shared/adamw0.05-vs-adaml21e-5/acc/ci}{[$+$80.2, $+$80.8]}
\pndef{e14d/frozen-cifar100-10t/uniform/shared/adamw0.05-vs-adaml21e-5/acc/diff}{$+$80.5}
\pndef{e14d/frozen-cifar100-10t/uniform/shared/adamw0.05-vs-adaml21e-5/acc/hw}{0.3}
\pndef{e14d/frozen-cifar100-10t/uniform/shared/adamw0.05-vs-adaml21e-5/acc/n}{10}
\pndef{e14d/frozen-cifar100-10t/uniform/shared/adamw0.05-vs-adaml21e-5/acc/p}{$<$0.001}
\pndef{e14d/frozen-cifar100-10t/uniform/shared/adamw0.05-vs-adaml21e-5/acc/wins}{10/10}
\pndef{e14d/frozen-cifar100-10t/uniform/shared/adamw0.05-vs-adaml21e-5/probe/ci}{[0.0, 0.0]}
\pndef{e14d/frozen-cifar100-10t/uniform/shared/adamw0.05-vs-adaml21e-5/probe/diff}{0.0}
\pndef{e14d/frozen-cifar100-10t/uniform/shared/adamw0.05-vs-adaml21e-5/probe/hw}{0.0}
\pndef{e14d/frozen-cifar100-10t/uniform/shared/adamw0.05-vs-adaml21e-5/probe/n}{10}
\pndef{e14d/frozen-cifar100-10t/uniform/shared/adamw0.05-vs-adaml21e-5/probe/p}{--}
\pndef{e14d/frozen-cifar100-10t/uniform/shared/adamw0.05-vs-adaml21e-5/probe/wins}{0/10}
\pndef{e14d/frozen-cifar100-10t/uniform/shared/adamw0.05-vs-adamw0.01/acc/ci}{[0.0, 0.0]}
\pndef{e14d/frozen-cifar100-10t/uniform/shared/adamw0.05-vs-adamw0.01/acc/diff}{0.0}
\pndef{e14d/frozen-cifar100-10t/uniform/shared/adamw0.05-vs-adamw0.01/acc/hw}{0.0}
\pndef{e14d/frozen-cifar100-10t/uniform/shared/adamw0.05-vs-adamw0.01/acc/n}{10}
\pndef{e14d/frozen-cifar100-10t/uniform/shared/adamw0.05-vs-adamw0.01/acc/p}{0.025}
\pndef{e14d/frozen-cifar100-10t/uniform/shared/adamw0.05-vs-adamw0.01/acc/wins}{7/10}
\pndef{e14d/frozen-cifar100-10t/uniform/shared/adamw0.05-vs-adamw0.01/probe/ci}{[0.0, 0.0]}
\pndef{e14d/frozen-cifar100-10t/uniform/shared/adamw0.05-vs-adamw0.01/probe/diff}{0.0}
\pndef{e14d/frozen-cifar100-10t/uniform/shared/adamw0.05-vs-adamw0.01/probe/hw}{0.0}
\pndef{e14d/frozen-cifar100-10t/uniform/shared/adamw0.05-vs-adamw0.01/probe/n}{10}
\pndef{e14d/frozen-cifar100-10t/uniform/shared/adamw0.05-vs-adamw0.01/probe/p}{--}
\pndef{e14d/frozen-cifar100-10t/uniform/shared/adamw0.05-vs-adamw0.01/probe/wins}{0/10}
\pndef{e14d/frozen-cifar100-10t/uniform/shared/adamw0.05-vs-adamw0.1/acc/ci}{[0.0, 0.0]}
\pndef{e14d/frozen-cifar100-10t/uniform/shared/adamw0.05-vs-adamw0.1/acc/diff}{0.0}
\pndef{e14d/frozen-cifar100-10t/uniform/shared/adamw0.05-vs-adamw0.1/acc/hw}{0.0}
\pndef{e14d/frozen-cifar100-10t/uniform/shared/adamw0.05-vs-adamw0.1/acc/n}{10}
\pndef{e14d/frozen-cifar100-10t/uniform/shared/adamw0.05-vs-adamw0.1/acc/p}{0.035}
\pndef{e14d/frozen-cifar100-10t/uniform/shared/adamw0.05-vs-adamw0.1/acc/wins}{1/10}
\pndef{e14d/frozen-cifar100-10t/uniform/shared/adamw0.05-vs-adamw0.1/probe/ci}{[0.0, 0.0]}
\pndef{e14d/frozen-cifar100-10t/uniform/shared/adamw0.05-vs-adamw0.1/probe/diff}{0.0}
\pndef{e14d/frozen-cifar100-10t/uniform/shared/adamw0.05-vs-adamw0.1/probe/hw}{0.0}
\pndef{e14d/frozen-cifar100-10t/uniform/shared/adamw0.05-vs-adamw0.1/probe/n}{10}
\pndef{e14d/frozen-cifar100-10t/uniform/shared/adamw0.05-vs-adamw0.1/probe/p}{--}
\pndef{e14d/frozen-cifar100-10t/uniform/shared/adamw0.05-vs-adamw0.1/probe/wins}{0/10}
\pndef{e14d/frozen-cifar100-10t/uniform/shared/adamw0.05-vs-sgd1e-4/acc/ci}{[$+$0.2, $+$0.4]}
\pndef{e14d/frozen-cifar100-10t/uniform/shared/adamw0.05-vs-sgd1e-4/acc/diff}{$+$0.3}
\pndef{e14d/frozen-cifar100-10t/uniform/shared/adamw0.05-vs-sgd1e-4/acc/hw}{0.1}
\pndef{e14d/frozen-cifar100-10t/uniform/shared/adamw0.05-vs-sgd1e-4/acc/n}{10}
\pndef{e14d/frozen-cifar100-10t/uniform/shared/adamw0.05-vs-sgd1e-4/acc/p}{$<$0.001}
\pndef{e14d/frozen-cifar100-10t/uniform/shared/adamw0.05-vs-sgd1e-4/acc/wins}{10/10}
\pndef{e14d/frozen-cifar100-10t/uniform/shared/adamw0.05-vs-sgd1e-4/probe/ci}{[0.0, 0.0]}
\pndef{e14d/frozen-cifar100-10t/uniform/shared/adamw0.05-vs-sgd1e-4/probe/diff}{0.0}
\pndef{e14d/frozen-cifar100-10t/uniform/shared/adamw0.05-vs-sgd1e-4/probe/hw}{0.0}
\pndef{e14d/frozen-cifar100-10t/uniform/shared/adamw0.05-vs-sgd1e-4/probe/n}{10}
\pndef{e14d/frozen-cifar100-10t/uniform/shared/adamw0.05-vs-sgd1e-4/probe/p}{--}
\pndef{e14d/frozen-cifar100-10t/uniform/shared/adamw0.05-vs-sgd1e-4/probe/wins}{0/10}
\pndef{e14d/frozen-cifar100-10t/uniform/shared/adamw0.1-vs-adam0/acc/ci}{[0.0, $+$0.1]}
\pndef{e14d/frozen-cifar100-10t/uniform/shared/adamw0.1-vs-adam0/acc/diff}{$+$0.1}
\pndef{e14d/frozen-cifar100-10t/uniform/shared/adamw0.1-vs-adam0/acc/hw}{0.0}
\pndef{e14d/frozen-cifar100-10t/uniform/shared/adamw0.1-vs-adam0/acc/n}{10}
\pndef{e14d/frozen-cifar100-10t/uniform/shared/adamw0.1-vs-adam0/acc/p}{0.006}
\pndef{e14d/frozen-cifar100-10t/uniform/shared/adamw0.1-vs-adam0/acc/wins}{8/10}
\pndef{e14d/frozen-cifar100-10t/uniform/shared/adamw0.1-vs-adam0/probe/ci}{[0.0, 0.0]}
\pndef{e14d/frozen-cifar100-10t/uniform/shared/adamw0.1-vs-adam0/probe/diff}{0.0}
\pndef{e14d/frozen-cifar100-10t/uniform/shared/adamw0.1-vs-adam0/probe/hw}{0.0}
\pndef{e14d/frozen-cifar100-10t/uniform/shared/adamw0.1-vs-adam0/probe/n}{10}
\pndef{e14d/frozen-cifar100-10t/uniform/shared/adamw0.1-vs-adam0/probe/p}{--}
\pndef{e14d/frozen-cifar100-10t/uniform/shared/adamw0.1-vs-adam0/probe/wins}{0/10}
\pndef{e14d/frozen-cifar100-10t/uniform/shared/adamw0.1-vs-adaml21e-3/acc/ci}{[$+$73.7, $+$75.5]}
\pndef{e14d/frozen-cifar100-10t/uniform/shared/adamw0.1-vs-adaml21e-3/acc/diff}{$+$74.6}
\pndef{e14d/frozen-cifar100-10t/uniform/shared/adamw0.1-vs-adaml21e-3/acc/hw}{0.9}
\pndef{e14d/frozen-cifar100-10t/uniform/shared/adamw0.1-vs-adaml21e-3/acc/n}{10}
\pndef{e14d/frozen-cifar100-10t/uniform/shared/adamw0.1-vs-adaml21e-3/acc/p}{$<$0.001}
\pndef{e14d/frozen-cifar100-10t/uniform/shared/adamw0.1-vs-adaml21e-3/acc/wins}{10/10}
\pndef{e14d/frozen-cifar100-10t/uniform/shared/adamw0.1-vs-adaml21e-3/probe/ci}{[0.0, 0.0]}
\pndef{e14d/frozen-cifar100-10t/uniform/shared/adamw0.1-vs-adaml21e-3/probe/diff}{0.0}
\pndef{e14d/frozen-cifar100-10t/uniform/shared/adamw0.1-vs-adaml21e-3/probe/hw}{0.0}
\pndef{e14d/frozen-cifar100-10t/uniform/shared/adamw0.1-vs-adaml21e-3/probe/n}{10}
\pndef{e14d/frozen-cifar100-10t/uniform/shared/adamw0.1-vs-adaml21e-3/probe/p}{--}
\pndef{e14d/frozen-cifar100-10t/uniform/shared/adamw0.1-vs-adaml21e-3/probe/wins}{0/10}
\pndef{e14d/frozen-cifar100-10t/uniform/shared/adamw0.1-vs-adaml21e-4/acc/ci}{[$+$78.0, $+$79.0]}
\pndef{e14d/frozen-cifar100-10t/uniform/shared/adamw0.1-vs-adaml21e-4/acc/diff}{$+$78.5}
\pndef{e14d/frozen-cifar100-10t/uniform/shared/adamw0.1-vs-adaml21e-4/acc/hw}{0.5}
\pndef{e14d/frozen-cifar100-10t/uniform/shared/adamw0.1-vs-adaml21e-4/acc/n}{10}
\pndef{e14d/frozen-cifar100-10t/uniform/shared/adamw0.1-vs-adaml21e-4/acc/p}{$<$0.001}
\pndef{e14d/frozen-cifar100-10t/uniform/shared/adamw0.1-vs-adaml21e-4/acc/wins}{10/10}
\pndef{e14d/frozen-cifar100-10t/uniform/shared/adamw0.1-vs-adaml21e-4/probe/ci}{[0.0, 0.0]}
\pndef{e14d/frozen-cifar100-10t/uniform/shared/adamw0.1-vs-adaml21e-4/probe/diff}{0.0}
\pndef{e14d/frozen-cifar100-10t/uniform/shared/adamw0.1-vs-adaml21e-4/probe/hw}{0.0}
\pndef{e14d/frozen-cifar100-10t/uniform/shared/adamw0.1-vs-adaml21e-4/probe/n}{10}
\pndef{e14d/frozen-cifar100-10t/uniform/shared/adamw0.1-vs-adaml21e-4/probe/p}{--}
\pndef{e14d/frozen-cifar100-10t/uniform/shared/adamw0.1-vs-adaml21e-4/probe/wins}{0/10}
\pndef{e14d/frozen-cifar100-10t/uniform/shared/adamw0.1-vs-adaml21e-5/acc/ci}{[$+$80.2, $+$80.8]}
\pndef{e14d/frozen-cifar100-10t/uniform/shared/adamw0.1-vs-adaml21e-5/acc/diff}{$+$80.5}
\pndef{e14d/frozen-cifar100-10t/uniform/shared/adamw0.1-vs-adaml21e-5/acc/hw}{0.3}
\pndef{e14d/frozen-cifar100-10t/uniform/shared/adamw0.1-vs-adaml21e-5/acc/n}{10}
\pndef{e14d/frozen-cifar100-10t/uniform/shared/adamw0.1-vs-adaml21e-5/acc/p}{$<$0.001}
\pndef{e14d/frozen-cifar100-10t/uniform/shared/adamw0.1-vs-adaml21e-5/acc/wins}{10/10}
\pndef{e14d/frozen-cifar100-10t/uniform/shared/adamw0.1-vs-adaml21e-5/probe/ci}{[0.0, 0.0]}
\pndef{e14d/frozen-cifar100-10t/uniform/shared/adamw0.1-vs-adaml21e-5/probe/diff}{0.0}
\pndef{e14d/frozen-cifar100-10t/uniform/shared/adamw0.1-vs-adaml21e-5/probe/hw}{0.0}
\pndef{e14d/frozen-cifar100-10t/uniform/shared/adamw0.1-vs-adaml21e-5/probe/n}{10}
\pndef{e14d/frozen-cifar100-10t/uniform/shared/adamw0.1-vs-adaml21e-5/probe/p}{--}
\pndef{e14d/frozen-cifar100-10t/uniform/shared/adamw0.1-vs-adaml21e-5/probe/wins}{0/10}
\pndef{e14d/frozen-cifar100-10t/uniform/shared/adamw0.1-vs-adamw0.01/acc/ci}{[0.0, $+$0.1]}
\pndef{e14d/frozen-cifar100-10t/uniform/shared/adamw0.1-vs-adamw0.01/acc/diff}{0.0}
\pndef{e14d/frozen-cifar100-10t/uniform/shared/adamw0.1-vs-adamw0.01/acc/hw}{0.0}
\pndef{e14d/frozen-cifar100-10t/uniform/shared/adamw0.1-vs-adamw0.01/acc/n}{10}
\pndef{e14d/frozen-cifar100-10t/uniform/shared/adamw0.1-vs-adamw0.01/acc/p}{0.009}
\pndef{e14d/frozen-cifar100-10t/uniform/shared/adamw0.1-vs-adamw0.01/acc/wins}{8/10}
\pndef{e14d/frozen-cifar100-10t/uniform/shared/adamw0.1-vs-adamw0.01/probe/ci}{[0.0, 0.0]}
\pndef{e14d/frozen-cifar100-10t/uniform/shared/adamw0.1-vs-adamw0.01/probe/diff}{0.0}
\pndef{e14d/frozen-cifar100-10t/uniform/shared/adamw0.1-vs-adamw0.01/probe/hw}{0.0}
\pndef{e14d/frozen-cifar100-10t/uniform/shared/adamw0.1-vs-adamw0.01/probe/n}{10}
\pndef{e14d/frozen-cifar100-10t/uniform/shared/adamw0.1-vs-adamw0.01/probe/p}{--}
\pndef{e14d/frozen-cifar100-10t/uniform/shared/adamw0.1-vs-adamw0.01/probe/wins}{0/10}
\pndef{e14d/frozen-cifar100-10t/uniform/shared/adamw0.1-vs-adamw0.05/acc/ci}{[0.0, 0.0]}
\pndef{e14d/frozen-cifar100-10t/uniform/shared/adamw0.1-vs-adamw0.05/acc/diff}{0.0}
\pndef{e14d/frozen-cifar100-10t/uniform/shared/adamw0.1-vs-adamw0.05/acc/hw}{0.0}
\pndef{e14d/frozen-cifar100-10t/uniform/shared/adamw0.1-vs-adamw0.05/acc/n}{10}
\pndef{e14d/frozen-cifar100-10t/uniform/shared/adamw0.1-vs-adamw0.05/acc/p}{0.035}
\pndef{e14d/frozen-cifar100-10t/uniform/shared/adamw0.1-vs-adamw0.05/acc/wins}{8/10}
\pndef{e14d/frozen-cifar100-10t/uniform/shared/adamw0.1-vs-adamw0.05/probe/ci}{[0.0, 0.0]}
\pndef{e14d/frozen-cifar100-10t/uniform/shared/adamw0.1-vs-adamw0.05/probe/diff}{0.0}
\pndef{e14d/frozen-cifar100-10t/uniform/shared/adamw0.1-vs-adamw0.05/probe/hw}{0.0}
\pndef{e14d/frozen-cifar100-10t/uniform/shared/adamw0.1-vs-adamw0.05/probe/n}{10}
\pndef{e14d/frozen-cifar100-10t/uniform/shared/adamw0.1-vs-adamw0.05/probe/p}{--}
\pndef{e14d/frozen-cifar100-10t/uniform/shared/adamw0.1-vs-adamw0.05/probe/wins}{0/10}
\pndef{e14d/frozen-cifar100-10t/uniform/shared/adamw0.1-vs-sgd1e-4/acc/ci}{[$+$0.3, $+$0.4]}
\pndef{e14d/frozen-cifar100-10t/uniform/shared/adamw0.1-vs-sgd1e-4/acc/diff}{$+$0.4}
\pndef{e14d/frozen-cifar100-10t/uniform/shared/adamw0.1-vs-sgd1e-4/acc/hw}{0.1}
\pndef{e14d/frozen-cifar100-10t/uniform/shared/adamw0.1-vs-sgd1e-4/acc/n}{10}
\pndef{e14d/frozen-cifar100-10t/uniform/shared/adamw0.1-vs-sgd1e-4/acc/p}{$<$0.001}
\pndef{e14d/frozen-cifar100-10t/uniform/shared/adamw0.1-vs-sgd1e-4/acc/wins}{10/10}
\pndef{e14d/frozen-cifar100-10t/uniform/shared/adamw0.1-vs-sgd1e-4/probe/ci}{[0.0, 0.0]}
\pndef{e14d/frozen-cifar100-10t/uniform/shared/adamw0.1-vs-sgd1e-4/probe/diff}{0.0}
\pndef{e14d/frozen-cifar100-10t/uniform/shared/adamw0.1-vs-sgd1e-4/probe/hw}{0.0}
\pndef{e14d/frozen-cifar100-10t/uniform/shared/adamw0.1-vs-sgd1e-4/probe/n}{10}
\pndef{e14d/frozen-cifar100-10t/uniform/shared/adamw0.1-vs-sgd1e-4/probe/p}{--}
\pndef{e14d/frozen-cifar100-10t/uniform/shared/adamw0.1-vs-sgd1e-4/probe/wins}{0/10}
\pndef{e14d/frozen-cifar100-10t/uniform/shared/sgd1e-4-vs-adam0/acc/ci}{[$-$0.4, $-$0.2]}
\pndef{e14d/frozen-cifar100-10t/uniform/shared/sgd1e-4-vs-adam0/acc/diff}{$-$0.3}
\pndef{e14d/frozen-cifar100-10t/uniform/shared/sgd1e-4-vs-adam0/acc/hw}{0.1}
\pndef{e14d/frozen-cifar100-10t/uniform/shared/sgd1e-4-vs-adam0/acc/n}{10}
\pndef{e14d/frozen-cifar100-10t/uniform/shared/sgd1e-4-vs-adam0/acc/p}{$<$0.001}
\pndef{e14d/frozen-cifar100-10t/uniform/shared/sgd1e-4-vs-adam0/acc/wins}{0/10}
\pndef{e14d/frozen-cifar100-10t/uniform/shared/sgd1e-4-vs-adam0/probe/ci}{[0.0, 0.0]}
\pndef{e14d/frozen-cifar100-10t/uniform/shared/sgd1e-4-vs-adam0/probe/diff}{0.0}
\pndef{e14d/frozen-cifar100-10t/uniform/shared/sgd1e-4-vs-adam0/probe/hw}{0.0}
\pndef{e14d/frozen-cifar100-10t/uniform/shared/sgd1e-4-vs-adam0/probe/n}{10}
\pndef{e14d/frozen-cifar100-10t/uniform/shared/sgd1e-4-vs-adam0/probe/p}{--}
\pndef{e14d/frozen-cifar100-10t/uniform/shared/sgd1e-4-vs-adam0/probe/wins}{0/10}
\pndef{e14d/frozen-cifar100-10t/uniform/shared/sgd1e-4-vs-adaml21e-3/acc/ci}{[$+$73.3, $+$75.1]}
\pndef{e14d/frozen-cifar100-10t/uniform/shared/sgd1e-4-vs-adaml21e-3/acc/diff}{$+$74.2}
\pndef{e14d/frozen-cifar100-10t/uniform/shared/sgd1e-4-vs-adaml21e-3/acc/hw}{0.9}
\pndef{e14d/frozen-cifar100-10t/uniform/shared/sgd1e-4-vs-adaml21e-3/acc/n}{10}
\pndef{e14d/frozen-cifar100-10t/uniform/shared/sgd1e-4-vs-adaml21e-3/acc/p}{$<$0.001}
\pndef{e14d/frozen-cifar100-10t/uniform/shared/sgd1e-4-vs-adaml21e-3/acc/wins}{10/10}
\pndef{e14d/frozen-cifar100-10t/uniform/shared/sgd1e-4-vs-adaml21e-3/probe/ci}{[0.0, 0.0]}
\pndef{e14d/frozen-cifar100-10t/uniform/shared/sgd1e-4-vs-adaml21e-3/probe/diff}{0.0}
\pndef{e14d/frozen-cifar100-10t/uniform/shared/sgd1e-4-vs-adaml21e-3/probe/hw}{0.0}
\pndef{e14d/frozen-cifar100-10t/uniform/shared/sgd1e-4-vs-adaml21e-3/probe/n}{10}
\pndef{e14d/frozen-cifar100-10t/uniform/shared/sgd1e-4-vs-adaml21e-3/probe/p}{--}
\pndef{e14d/frozen-cifar100-10t/uniform/shared/sgd1e-4-vs-adaml21e-3/probe/wins}{0/10}
\pndef{e14d/frozen-cifar100-10t/uniform/shared/sgd1e-4-vs-adaml21e-4/acc/ci}{[$+$77.7, $+$78.6]}
\pndef{e14d/frozen-cifar100-10t/uniform/shared/sgd1e-4-vs-adaml21e-4/acc/diff}{$+$78.1}
\pndef{e14d/frozen-cifar100-10t/uniform/shared/sgd1e-4-vs-adaml21e-4/acc/hw}{0.4}
\pndef{e14d/frozen-cifar100-10t/uniform/shared/sgd1e-4-vs-adaml21e-4/acc/n}{10}
\pndef{e14d/frozen-cifar100-10t/uniform/shared/sgd1e-4-vs-adaml21e-4/acc/p}{$<$0.001}
\pndef{e14d/frozen-cifar100-10t/uniform/shared/sgd1e-4-vs-adaml21e-4/acc/wins}{10/10}
\pndef{e14d/frozen-cifar100-10t/uniform/shared/sgd1e-4-vs-adaml21e-4/probe/ci}{[0.0, 0.0]}
\pndef{e14d/frozen-cifar100-10t/uniform/shared/sgd1e-4-vs-adaml21e-4/probe/diff}{0.0}
\pndef{e14d/frozen-cifar100-10t/uniform/shared/sgd1e-4-vs-adaml21e-4/probe/hw}{0.0}
\pndef{e14d/frozen-cifar100-10t/uniform/shared/sgd1e-4-vs-adaml21e-4/probe/n}{10}
\pndef{e14d/frozen-cifar100-10t/uniform/shared/sgd1e-4-vs-adaml21e-4/probe/p}{--}
\pndef{e14d/frozen-cifar100-10t/uniform/shared/sgd1e-4-vs-adaml21e-4/probe/wins}{0/10}
\pndef{e14d/frozen-cifar100-10t/uniform/shared/sgd1e-4-vs-adaml21e-5/acc/ci}{[$+$79.8, $+$80.5]}
\pndef{e14d/frozen-cifar100-10t/uniform/shared/sgd1e-4-vs-adaml21e-5/acc/diff}{$+$80.2}
\pndef{e14d/frozen-cifar100-10t/uniform/shared/sgd1e-4-vs-adaml21e-5/acc/hw}{0.3}
\pndef{e14d/frozen-cifar100-10t/uniform/shared/sgd1e-4-vs-adaml21e-5/acc/n}{10}
\pndef{e14d/frozen-cifar100-10t/uniform/shared/sgd1e-4-vs-adaml21e-5/acc/p}{$<$0.001}
\pndef{e14d/frozen-cifar100-10t/uniform/shared/sgd1e-4-vs-adaml21e-5/acc/wins}{10/10}
\pndef{e14d/frozen-cifar100-10t/uniform/shared/sgd1e-4-vs-adaml21e-5/probe/ci}{[0.0, 0.0]}
\pndef{e14d/frozen-cifar100-10t/uniform/shared/sgd1e-4-vs-adaml21e-5/probe/diff}{0.0}
\pndef{e14d/frozen-cifar100-10t/uniform/shared/sgd1e-4-vs-adaml21e-5/probe/hw}{0.0}
\pndef{e14d/frozen-cifar100-10t/uniform/shared/sgd1e-4-vs-adaml21e-5/probe/n}{10}
\pndef{e14d/frozen-cifar100-10t/uniform/shared/sgd1e-4-vs-adaml21e-5/probe/p}{--}
\pndef{e14d/frozen-cifar100-10t/uniform/shared/sgd1e-4-vs-adaml21e-5/probe/wins}{0/10}
\pndef{e14d/frozen-cifar100-10t/uniform/shared/sgd1e-4-vs-adamw0.01/acc/ci}{[$-$0.4, $-$0.2]}
\pndef{e14d/frozen-cifar100-10t/uniform/shared/sgd1e-4-vs-adamw0.01/acc/diff}{$-$0.3}
\pndef{e14d/frozen-cifar100-10t/uniform/shared/sgd1e-4-vs-adamw0.01/acc/hw}{0.1}
\pndef{e14d/frozen-cifar100-10t/uniform/shared/sgd1e-4-vs-adamw0.01/acc/n}{10}
\pndef{e14d/frozen-cifar100-10t/uniform/shared/sgd1e-4-vs-adamw0.01/acc/p}{$<$0.001}
\pndef{e14d/frozen-cifar100-10t/uniform/shared/sgd1e-4-vs-adamw0.01/acc/wins}{0/10}
\pndef{e14d/frozen-cifar100-10t/uniform/shared/sgd1e-4-vs-adamw0.01/probe/ci}{[0.0, 0.0]}
\pndef{e14d/frozen-cifar100-10t/uniform/shared/sgd1e-4-vs-adamw0.01/probe/diff}{0.0}
\pndef{e14d/frozen-cifar100-10t/uniform/shared/sgd1e-4-vs-adamw0.01/probe/hw}{0.0}
\pndef{e14d/frozen-cifar100-10t/uniform/shared/sgd1e-4-vs-adamw0.01/probe/n}{10}
\pndef{e14d/frozen-cifar100-10t/uniform/shared/sgd1e-4-vs-adamw0.01/probe/p}{--}
\pndef{e14d/frozen-cifar100-10t/uniform/shared/sgd1e-4-vs-adamw0.01/probe/wins}{0/10}
\pndef{e14d/frozen-cifar100-10t/uniform/shared/sgd1e-4-vs-adamw0.05/acc/ci}{[$-$0.4, $-$0.2]}
\pndef{e14d/frozen-cifar100-10t/uniform/shared/sgd1e-4-vs-adamw0.05/acc/diff}{$-$0.3}
\pndef{e14d/frozen-cifar100-10t/uniform/shared/sgd1e-4-vs-adamw0.05/acc/hw}{0.1}
\pndef{e14d/frozen-cifar100-10t/uniform/shared/sgd1e-4-vs-adamw0.05/acc/n}{10}
\pndef{e14d/frozen-cifar100-10t/uniform/shared/sgd1e-4-vs-adamw0.05/acc/p}{$<$0.001}
\pndef{e14d/frozen-cifar100-10t/uniform/shared/sgd1e-4-vs-adamw0.05/acc/wins}{0/10}
\pndef{e14d/frozen-cifar100-10t/uniform/shared/sgd1e-4-vs-adamw0.05/probe/ci}{[0.0, 0.0]}
\pndef{e14d/frozen-cifar100-10t/uniform/shared/sgd1e-4-vs-adamw0.05/probe/diff}{0.0}
\pndef{e14d/frozen-cifar100-10t/uniform/shared/sgd1e-4-vs-adamw0.05/probe/hw}{0.0}
\pndef{e14d/frozen-cifar100-10t/uniform/shared/sgd1e-4-vs-adamw0.05/probe/n}{10}
\pndef{e14d/frozen-cifar100-10t/uniform/shared/sgd1e-4-vs-adamw0.05/probe/p}{--}
\pndef{e14d/frozen-cifar100-10t/uniform/shared/sgd1e-4-vs-adamw0.05/probe/wins}{0/10}
\pndef{e14d/frozen-cifar100-10t/uniform/shared/sgd1e-4-vs-adamw0.1/acc/ci}{[$-$0.4, $-$0.3]}
\pndef{e14d/frozen-cifar100-10t/uniform/shared/sgd1e-4-vs-adamw0.1/acc/diff}{$-$0.4}
\pndef{e14d/frozen-cifar100-10t/uniform/shared/sgd1e-4-vs-adamw0.1/acc/hw}{0.1}
\pndef{e14d/frozen-cifar100-10t/uniform/shared/sgd1e-4-vs-adamw0.1/acc/n}{10}
\pndef{e14d/frozen-cifar100-10t/uniform/shared/sgd1e-4-vs-adamw0.1/acc/p}{$<$0.001}
\pndef{e14d/frozen-cifar100-10t/uniform/shared/sgd1e-4-vs-adamw0.1/acc/wins}{0/10}
\pndef{e14d/frozen-cifar100-10t/uniform/shared/sgd1e-4-vs-adamw0.1/probe/ci}{[0.0, 0.0]}
\pndef{e14d/frozen-cifar100-10t/uniform/shared/sgd1e-4-vs-adamw0.1/probe/diff}{0.0}
\pndef{e14d/frozen-cifar100-10t/uniform/shared/sgd1e-4-vs-adamw0.1/probe/hw}{0.0}
\pndef{e14d/frozen-cifar100-10t/uniform/shared/sgd1e-4-vs-adamw0.1/probe/n}{10}
\pndef{e14d/frozen-cifar100-10t/uniform/shared/sgd1e-4-vs-adamw0.1/probe/p}{--}
\pndef{e14d/frozen-cifar100-10t/uniform/shared/sgd1e-4-vs-adamw0.1/probe/wins}{0/10}
\pndef{e14d/frozen-cifar100-10t/uniform/shared_reinit/adam0-vs-adaml21e-4/acc/ci}{[$+$75.4, $+$77.3]}
\pndef{e14d/frozen-cifar100-10t/uniform/shared_reinit/adam0-vs-adaml21e-4/acc/diff}{$+$76.3}
\pndef{e14d/frozen-cifar100-10t/uniform/shared_reinit/adam0-vs-adaml21e-4/acc/hw}{0.9}
\pndef{e14d/frozen-cifar100-10t/uniform/shared_reinit/adam0-vs-adaml21e-4/acc/n}{10}
\pndef{e14d/frozen-cifar100-10t/uniform/shared_reinit/adam0-vs-adaml21e-4/acc/p}{$<$0.001}
\pndef{e14d/frozen-cifar100-10t/uniform/shared_reinit/adam0-vs-adaml21e-4/acc/wins}{10/10}
\pndef{e14d/frozen-cifar100-10t/uniform/shared_reinit/adam0-vs-adaml21e-4/probe/ci}{[0.0, 0.0]}
\pndef{e14d/frozen-cifar100-10t/uniform/shared_reinit/adam0-vs-adaml21e-4/probe/diff}{0.0}
\pndef{e14d/frozen-cifar100-10t/uniform/shared_reinit/adam0-vs-adaml21e-4/probe/hw}{0.0}
\pndef{e14d/frozen-cifar100-10t/uniform/shared_reinit/adam0-vs-adaml21e-4/probe/n}{10}
\pndef{e14d/frozen-cifar100-10t/uniform/shared_reinit/adam0-vs-adaml21e-4/probe/p}{--}
\pndef{e14d/frozen-cifar100-10t/uniform/shared_reinit/adam0-vs-adaml21e-4/probe/wins}{0/10}
\pndef{e14d/frozen-cifar100-10t/uniform/shared_reinit/adam0-vs-adamw0.05/acc/ci}{[$-$0.2, $+$0.1]}
\pndef{e14d/frozen-cifar100-10t/uniform/shared_reinit/adam0-vs-adamw0.05/acc/diff}{0.0}
\pndef{e14d/frozen-cifar100-10t/uniform/shared_reinit/adam0-vs-adamw0.05/acc/hw}{0.1}
\pndef{e14d/frozen-cifar100-10t/uniform/shared_reinit/adam0-vs-adamw0.05/acc/n}{10}
\pndef{e14d/frozen-cifar100-10t/uniform/shared_reinit/adam0-vs-adamw0.05/acc/p}{0.540}
\pndef{e14d/frozen-cifar100-10t/uniform/shared_reinit/adam0-vs-adamw0.05/acc/wins}{4/10}
\pndef{e14d/frozen-cifar100-10t/uniform/shared_reinit/adam0-vs-adamw0.05/probe/ci}{[0.0, 0.0]}
\pndef{e14d/frozen-cifar100-10t/uniform/shared_reinit/adam0-vs-adamw0.05/probe/diff}{0.0}
\pndef{e14d/frozen-cifar100-10t/uniform/shared_reinit/adam0-vs-adamw0.05/probe/hw}{0.0}
\pndef{e14d/frozen-cifar100-10t/uniform/shared_reinit/adam0-vs-adamw0.05/probe/n}{10}
\pndef{e14d/frozen-cifar100-10t/uniform/shared_reinit/adam0-vs-adamw0.05/probe/p}{--}
\pndef{e14d/frozen-cifar100-10t/uniform/shared_reinit/adam0-vs-adamw0.05/probe/wins}{0/10}
\pndef{e14d/frozen-cifar100-10t/uniform/shared_reinit/adaml21e-4-vs-adam0/acc/ci}{[$-$77.3, $-$75.4]}
\pndef{e14d/frozen-cifar100-10t/uniform/shared_reinit/adaml21e-4-vs-adam0/acc/diff}{$-$76.3}
\pndef{e14d/frozen-cifar100-10t/uniform/shared_reinit/adaml21e-4-vs-adam0/acc/hw}{0.9}
\pndef{e14d/frozen-cifar100-10t/uniform/shared_reinit/adaml21e-4-vs-adam0/acc/n}{10}
\pndef{e14d/frozen-cifar100-10t/uniform/shared_reinit/adaml21e-4-vs-adam0/acc/p}{$<$0.001}
\pndef{e14d/frozen-cifar100-10t/uniform/shared_reinit/adaml21e-4-vs-adam0/acc/wins}{0/10}
\pndef{e14d/frozen-cifar100-10t/uniform/shared_reinit/adaml21e-4-vs-adam0/probe/ci}{[0.0, 0.0]}
\pndef{e14d/frozen-cifar100-10t/uniform/shared_reinit/adaml21e-4-vs-adam0/probe/diff}{0.0}
\pndef{e14d/frozen-cifar100-10t/uniform/shared_reinit/adaml21e-4-vs-adam0/probe/hw}{0.0}
\pndef{e14d/frozen-cifar100-10t/uniform/shared_reinit/adaml21e-4-vs-adam0/probe/n}{10}
\pndef{e14d/frozen-cifar100-10t/uniform/shared_reinit/adaml21e-4-vs-adam0/probe/p}{--}
\pndef{e14d/frozen-cifar100-10t/uniform/shared_reinit/adaml21e-4-vs-adam0/probe/wins}{0/10}
\pndef{e14d/frozen-cifar100-10t/uniform/shared_reinit/adaml21e-4-vs-adamw0.05/acc/ci}{[$-$77.3, $-$75.4]}
\pndef{e14d/frozen-cifar100-10t/uniform/shared_reinit/adaml21e-4-vs-adamw0.05/acc/diff}{$-$76.4}
\pndef{e14d/frozen-cifar100-10t/uniform/shared_reinit/adaml21e-4-vs-adamw0.05/acc/hw}{0.9}
\pndef{e14d/frozen-cifar100-10t/uniform/shared_reinit/adaml21e-4-vs-adamw0.05/acc/n}{10}
\pndef{e14d/frozen-cifar100-10t/uniform/shared_reinit/adaml21e-4-vs-adamw0.05/acc/p}{$<$0.001}
\pndef{e14d/frozen-cifar100-10t/uniform/shared_reinit/adaml21e-4-vs-adamw0.05/acc/wins}{0/10}
\pndef{e14d/frozen-cifar100-10t/uniform/shared_reinit/adaml21e-4-vs-adamw0.05/probe/ci}{[0.0, 0.0]}
\pndef{e14d/frozen-cifar100-10t/uniform/shared_reinit/adaml21e-4-vs-adamw0.05/probe/diff}{0.0}
\pndef{e14d/frozen-cifar100-10t/uniform/shared_reinit/adaml21e-4-vs-adamw0.05/probe/hw}{0.0}
\pndef{e14d/frozen-cifar100-10t/uniform/shared_reinit/adaml21e-4-vs-adamw0.05/probe/n}{10}
\pndef{e14d/frozen-cifar100-10t/uniform/shared_reinit/adaml21e-4-vs-adamw0.05/probe/p}{--}
\pndef{e14d/frozen-cifar100-10t/uniform/shared_reinit/adaml21e-4-vs-adamw0.05/probe/wins}{0/10}
\pndef{e14d/frozen-cifar100-10t/uniform/shared_reinit/adamw0.05-vs-adam0/acc/ci}{[$-$0.1, $+$0.2]}
\pndef{e14d/frozen-cifar100-10t/uniform/shared_reinit/adamw0.05-vs-adam0/acc/diff}{0.0}
\pndef{e14d/frozen-cifar100-10t/uniform/shared_reinit/adamw0.05-vs-adam0/acc/hw}{0.1}
\pndef{e14d/frozen-cifar100-10t/uniform/shared_reinit/adamw0.05-vs-adam0/acc/n}{10}
\pndef{e14d/frozen-cifar100-10t/uniform/shared_reinit/adamw0.05-vs-adam0/acc/p}{0.540}
\pndef{e14d/frozen-cifar100-10t/uniform/shared_reinit/adamw0.05-vs-adam0/acc/wins}{6/10}
\pndef{e14d/frozen-cifar100-10t/uniform/shared_reinit/adamw0.05-vs-adam0/probe/ci}{[0.0, 0.0]}
\pndef{e14d/frozen-cifar100-10t/uniform/shared_reinit/adamw0.05-vs-adam0/probe/diff}{0.0}
\pndef{e14d/frozen-cifar100-10t/uniform/shared_reinit/adamw0.05-vs-adam0/probe/hw}{0.0}
\pndef{e14d/frozen-cifar100-10t/uniform/shared_reinit/adamw0.05-vs-adam0/probe/n}{10}
\pndef{e14d/frozen-cifar100-10t/uniform/shared_reinit/adamw0.05-vs-adam0/probe/p}{--}
\pndef{e14d/frozen-cifar100-10t/uniform/shared_reinit/adamw0.05-vs-adam0/probe/wins}{0/10}
\pndef{e14d/frozen-cifar100-10t/uniform/shared_reinit/adamw0.05-vs-adaml21e-4/acc/ci}{[$+$75.4, $+$77.3]}
\pndef{e14d/frozen-cifar100-10t/uniform/shared_reinit/adamw0.05-vs-adaml21e-4/acc/diff}{$+$76.4}
\pndef{e14d/frozen-cifar100-10t/uniform/shared_reinit/adamw0.05-vs-adaml21e-4/acc/hw}{0.9}
\pndef{e14d/frozen-cifar100-10t/uniform/shared_reinit/adamw0.05-vs-adaml21e-4/acc/n}{10}
\pndef{e14d/frozen-cifar100-10t/uniform/shared_reinit/adamw0.05-vs-adaml21e-4/acc/p}{$<$0.001}
\pndef{e14d/frozen-cifar100-10t/uniform/shared_reinit/adamw0.05-vs-adaml21e-4/acc/wins}{10/10}
\pndef{e14d/frozen-cifar100-10t/uniform/shared_reinit/adamw0.05-vs-adaml21e-4/probe/ci}{[0.0, 0.0]}
\pndef{e14d/frozen-cifar100-10t/uniform/shared_reinit/adamw0.05-vs-adaml21e-4/probe/diff}{0.0}
\pndef{e14d/frozen-cifar100-10t/uniform/shared_reinit/adamw0.05-vs-adaml21e-4/probe/hw}{0.0}
\pndef{e14d/frozen-cifar100-10t/uniform/shared_reinit/adamw0.05-vs-adaml21e-4/probe/n}{10}
\pndef{e14d/frozen-cifar100-10t/uniform/shared_reinit/adamw0.05-vs-adaml21e-4/probe/p}{--}
\pndef{e14d/frozen-cifar100-10t/uniform/shared_reinit/adamw0.05-vs-adaml21e-4/probe/wins}{0/10}
\pndef{e14k/er/adam0/keep-vs-reset/ci}{[$+$0.1, $+$1.1]}
\pndef{e14k/er/adam0/keep-vs-reset/diff}{$+$0.6}
\pndef{e14k/er/adam0/keep-vs-reset/hw}{0.5}
\pndef{e14k/er/adam0/keep-vs-reset/n}{3}
\pndef{e14k/er/adam0/keep-vs-reset/p}{0.042}
\pndef{e14k/er/adam0/keep-vs-reset/wins}{3/3}
\pndef{e14k/er/adaml21e-4/keep-vs-reset/ci}{[$+$2.0, $+$4.6]}
\pndef{e14k/er/adaml21e-4/keep-vs-reset/diff}{$+$3.3}
\pndef{e14k/er/adaml21e-4/keep-vs-reset/hw}{1.3}
\pndef{e14k/er/adaml21e-4/keep-vs-reset/n}{3}
\pndef{e14k/er/adaml21e-4/keep-vs-reset/p}{0.008}
\pndef{e14k/er/adaml21e-4/keep-vs-reset/wins}{3/3}
\pndef{e14k/er/adamw0.05/keep-vs-reset/ci}{[$-$0.5, $+$1.8]}
\pndef{e14k/er/adamw0.05/keep-vs-reset/diff}{$+$0.6}
\pndef{e14k/er/adamw0.05/keep-vs-reset/hw}{1.1}
\pndef{e14k/er/adamw0.05/keep-vs-reset/n}{3}
\pndef{e14k/er/adamw0.05/keep-vs-reset/p}{0.146}
\pndef{e14k/er/adamw0.05/keep-vs-reset/wins}{3/3}
\pndef{e14k/uniform/adam0/keep-vs-reset/ci}{[$+$0.8, $+$7.7]}
\pndef{e14k/uniform/adam0/keep-vs-reset/diff}{$+$4.3}
\pndef{e14k/uniform/adam0/keep-vs-reset/hw}{3.5}
\pndef{e14k/uniform/adam0/keep-vs-reset/n}{3}
\pndef{e14k/uniform/adam0/keep-vs-reset/p}{0.034}
\pndef{e14k/uniform/adam0/keep-vs-reset/wins}{3/3}
\pndef{e14k/uniform/adaml21e-4/keep-vs-reset/ci}{[$+$61.2, $+$70.4]}
\pndef{e14k/uniform/adaml21e-4/keep-vs-reset/diff}{$+$65.8}
\pndef{e14k/uniform/adaml21e-4/keep-vs-reset/hw}{4.6}
\pndef{e14k/uniform/adaml21e-4/keep-vs-reset/n}{3}
\pndef{e14k/uniform/adaml21e-4/keep-vs-reset/p}{$<$0.001}
\pndef{e14k/uniform/adaml21e-4/keep-vs-reset/wins}{3/3}
\pndef{e14k/uniform/adamw0.05/keep-vs-reset/ci}{[$+$2.7, $+$5.7]}
\pndef{e14k/uniform/adamw0.05/keep-vs-reset/diff}{$+$4.2}
\pndef{e14k/uniform/adamw0.05/keep-vs-reset/hw}{1.5}
\pndef{e14k/uniform/adamw0.05/keep-vs-reset/n}{3}
\pndef{e14k/uniform/adamw0.05/keep-vs-reset/p}{0.007}
\pndef{e14k/uniform/adamw0.05/keep-vs-reset/wins}{3/3}
\pndef{e14lr/er/adaml21e-4-vs-adamw0.05/best/ci}{[$-$2.1, $-$0.6]}
\pndef{e14lr/er/adaml21e-4-vs-adamw0.05/best/diff}{$-$1.4}
\pndef{e14lr/er/adaml21e-4-vs-adamw0.05/best/hw}{0.7}
\pndef{e14lr/er/adaml21e-4-vs-adamw0.05/best/n}{3}
\pndef{e14lr/er/adaml21e-4-vs-adamw0.05/best/p}{0.014}
\pndef{e14lr/er/adaml21e-4-vs-adamw0.05/best/wins}{0/3}
\pndef{e14lr/er/adaml21e-4/bestlr}{3e-05}
\pndef{e14lr/er/adaml21e-4/lr0.0001}{93.1}
\pndef{e14lr/er/adaml21e-4/lr0.0001sd}{0.4}
\pndef{e14lr/er/adaml21e-4/lr0.0003}{87.7}
\pndef{e14lr/er/adaml21e-4/lr0.0003sd}{0.3}
\pndef{e14lr/er/adaml21e-4/lr3e-05}{95.9}
\pndef{e14lr/er/adaml21e-4/lr3e-05sd}{0.2}
\pndef{e14lr/er/adaml21e-4/nsel}{3}
\pndef{e14lr/er/adamw0.05/bestlr}{3e-05}
\pndef{e14lr/er/adamw0.05/lr0.0001}{96.2}
\pndef{e14lr/er/adamw0.05/lr0.0001sd}{0.4}
\pndef{e14lr/er/adamw0.05/lr0.0003}{92.1}
\pndef{e14lr/er/adamw0.05/lr0.0003sd}{0.2}
\pndef{e14lr/er/adamw0.05/lr3e-05}{97.3}
\pndef{e14lr/er/adamw0.05/lr3e-05sd}{0.1}
\pndef{e14lr/er/adamw0.05/nsel}{3}
\pndef{e14lr/uniform/adaml21e-4-vs-adamw0.05/best/ci}{[$-$58.9, $-$43.1]}
\pndef{e14lr/uniform/adaml21e-4-vs-adamw0.05/best/diff}{$-$51.0}
\pndef{e14lr/uniform/adaml21e-4-vs-adamw0.05/best/hw}{7.9}
\pndef{e14lr/uniform/adaml21e-4-vs-adamw0.05/best/n}{3}
\pndef{e14lr/uniform/adaml21e-4-vs-adamw0.05/best/p}{0.001}
\pndef{e14lr/uniform/adaml21e-4-vs-adamw0.05/best/wins}{0/3}
\pndef{e14lr/uniform/adaml21e-4/bestlr}{3e-05}
\pndef{e14lr/uniform/adaml21e-4/lr0.0001}{25.2}
\pndef{e14lr/uniform/adaml21e-4/lr0.0001sd}{1.5}
\pndef{e14lr/uniform/adaml21e-4/lr0.0003}{28.2}
\pndef{e14lr/uniform/adaml21e-4/lr0.0003sd}{3.3}
\pndef{e14lr/uniform/adaml21e-4/lr3e-05}{38.1}
\pndef{e14lr/uniform/adaml21e-4/lr3e-05sd}{3.5}
\pndef{e14lr/uniform/adaml21e-4/nsel}{3}
\pndef{e14lr/uniform/adamw0.05/bestlr}{0.0001}
\pndef{e14lr/uniform/adamw0.05/lr0.0001}{88.7}
\pndef{e14lr/uniform/adamw0.05/lr0.0001sd}{0.8}
\pndef{e14lr/uniform/adamw0.05/lr0.0003}{76.0}
\pndef{e14lr/uniform/adamw0.05/lr0.0003sd}{0.6}
\pndef{e14lr/uniform/adamw0.05/lr3e-05}{87.1}
\pndef{e14lr/uniform/adamw0.05/lr3e-05sd}{1.9}
\pndef{e14lr/uniform/adamw0.05/nsel}{3}
\pndef{e16/layeredav/lam0.0001/adamwkeep/halved}{0}
\pndef{e16/layeredav/lam0.0001/adamwkeep/halvedsd}{0}
\pndef{e16/layeredav/lam0.0001/adamwkeep/n}{5}
\pndef{e16/layeredav/lam0.0001/adamwkeep/norm1000}{0.95}
\pndef{e16/layeredav/lam0.0001/adamwkeep/norm1000sd}{0.00}
\pndef{e16/layeredav/lam0.0001/adamwkeep/norm2500}{0.88}
\pndef{e16/layeredav/lam0.0001/adamwkeep/norm2500sd}{0.00}
\pndef{e16/layeredav/lam0.0001/adamwkeep/norm5000}{0.78}
\pndef{e16/layeredav/lam0.0001/adamwkeep/norm5000sd}{0.00}
\pndef{e16/layeredav/lam0.0001/adamwkeep/p1end}{29.7}
\pndef{e16/layeredav/lam0.0001/adamwkeep/p1endsd}{0.7}
\pndef{e16/layeredav/lam0.0001/adamwkeep/steps}{9360}
\pndef{e16/layeredav/lam0.0001/keep/halved}{100}
\pndef{e16/layeredav/lam0.0001/keep/halvedsd}{0}
\pndef{e16/layeredav/lam0.0001/keep/mop}{1.00}
\pndef{e16/layeredav/lam0.0001/keep/mopsd}{0.00}
\pndef{e16/layeredav/lam0.0001/keep/n}{5}
\pndef{e16/layeredav/lam0.0001/keep/norm1000}{0.99}
\pndef{e16/layeredav/lam0.0001/keep/norm1000sd}{0.00}
\pndef{e16/layeredav/lam0.0001/keep/norm2500}{0.94}
\pndef{e16/layeredav/lam0.0001/keep/norm2500sd}{0.00}
\pndef{e16/layeredav/lam0.0001/keep/norm5000}{0.75}
\pndef{e16/layeredav/lam0.0001/keep/norm5000sd}{0.00}
\pndef{e16/layeredav/lam0.0001/keep/p1end}{28.2}
\pndef{e16/layeredav/lam0.0001/keep/p1endsd}{0.6}
\pndef{e16/layeredav/lam0.0001/keep/pred1000}{0.98}
\pndef{e16/layeredav/lam0.0001/keep/pred1000sd}{0.00}
\pndef{e16/layeredav/lam0.0001/keep/pred2500}{0.94}
\pndef{e16/layeredav/lam0.0001/keep/pred2500sd}{0.00}
\pndef{e16/layeredav/lam0.0001/keep/pred5000}{0.75}
\pndef{e16/layeredav/lam0.0001/keep/pred5000sd}{0.00}
\pndef{e16/layeredav/lam0.0001/keep/rho}{0.95}
\pndef{e16/layeredav/lam0.0001/keep/rhosd}{0.01}
\pndef{e16/layeredav/lam0.0001/keep/steps}{9360}
\pndef{e16/layeredav/lam0.0001/keep/transient}{3}
\pndef{e16/layeredav/lam0.0001/keep/w15}{100}
\pndef{e16/layeredav/lam0.0001/keep/w15sd}{0}
\pndef{e16/layeredav/lam0.0001/reset/halved}{100}
\pndef{e16/layeredav/lam0.0001/reset/halvedsd}{0}
\pndef{e16/layeredav/lam0.0001/reset/n}{5}
\pndef{e16/layeredav/lam0.0001/reset/norm1000}{0.00}
\pndef{e16/layeredav/lam0.0001/reset/norm1000sd}{0.00}
\pndef{e16/layeredav/lam0.0001/reset/norm2500}{0.00}
\pndef{e16/layeredav/lam0.0001/reset/norm2500sd}{0.00}
\pndef{e16/layeredav/lam0.0001/reset/norm5000}{0.00}
\pndef{e16/layeredav/lam0.0001/reset/norm5000sd}{0.00}
\pndef{e16/layeredav/lam0.0001/reset/p1end}{16.6}
\pndef{e16/layeredav/lam0.0001/reset/p1endsd}{2.0}
\pndef{e16/layeredav/lam0.0001/reset/steps}{9360}
\pndef{e16/layeredav/lam0.0005/adamwkeep/halved}{0}
\pndef{e16/layeredav/lam0.0005/adamwkeep/halvedsd}{0}
\pndef{e16/layeredav/lam0.0005/adamwkeep/n}{5}
\pndef{e16/layeredav/lam0.0005/adamwkeep/norm1000}{0.95}
\pndef{e16/layeredav/lam0.0005/adamwkeep/norm1000sd}{0.00}
\pndef{e16/layeredav/lam0.0005/adamwkeep/norm2500}{0.88}
\pndef{e16/layeredav/lam0.0005/adamwkeep/norm2500sd}{0.00}
\pndef{e16/layeredav/lam0.0005/adamwkeep/norm5000}{0.78}
\pndef{e16/layeredav/lam0.0005/adamwkeep/norm5000sd}{0.00}
\pndef{e16/layeredav/lam0.0005/adamwkeep/p1end}{27.0}
\pndef{e16/layeredav/lam0.0005/adamwkeep/p1endsd}{1.9}
\pndef{e16/layeredav/lam0.0005/adamwkeep/steps}{9360}
\pndef{e16/layeredav/lam0.0005/keep/halved}{100}
\pndef{e16/layeredav/lam0.0005/keep/halvedsd}{0}
\pndef{e16/layeredav/lam0.0005/keep/mop}{1.01}
\pndef{e16/layeredav/lam0.0005/keep/mopsd}{0.00}
\pndef{e16/layeredav/lam0.0005/keep/n}{5}
\pndef{e16/layeredav/lam0.0005/keep/norm1000}{0.89}
\pndef{e16/layeredav/lam0.0005/keep/norm1000sd}{0.00}
\pndef{e16/layeredav/lam0.0005/keep/norm2500}{0.64}
\pndef{e16/layeredav/lam0.0005/keep/norm2500sd}{0.00}
\pndef{e16/layeredav/lam0.0005/keep/norm5000}{0.18}
\pndef{e16/layeredav/lam0.0005/keep/norm5000sd}{0.00}
\pndef{e16/layeredav/lam0.0005/keep/p1end}{16.7}
\pndef{e16/layeredav/lam0.0005/keep/p1endsd}{0.0}
\pndef{e16/layeredav/lam0.0005/keep/pred1000}{0.89}
\pndef{e16/layeredav/lam0.0005/keep/pred1000sd}{0.00}
\pndef{e16/layeredav/lam0.0005/keep/pred2500}{0.64}
\pndef{e16/layeredav/lam0.0005/keep/pred2500sd}{0.00}
\pndef{e16/layeredav/lam0.0005/keep/pred5000}{0.18}
\pndef{e16/layeredav/lam0.0005/keep/pred5000sd}{0.00}
\pndef{e16/layeredav/lam0.0005/keep/rho}{0.96}
\pndef{e16/layeredav/lam0.0005/keep/rhosd}{0.02}
\pndef{e16/layeredav/lam0.0005/keep/steps}{9360}
\pndef{e16/layeredav/lam0.0005/keep/transient}{4}
\pndef{e16/layeredav/lam0.0005/keep/w15}{99}
\pndef{e16/layeredav/lam0.0005/keep/w15sd}{0}
\pndef{e16/layeredav/lam0.0005/reset/halved}{100}
\pndef{e16/layeredav/lam0.0005/reset/halvedsd}{0}
\pndef{e16/layeredav/lam0.0005/reset/n}{5}
\pndef{e16/layeredav/lam0.0005/reset/norm1000}{0.00}
\pndef{e16/layeredav/lam0.0005/reset/norm1000sd}{0.00}
\pndef{e16/layeredav/lam0.0005/reset/norm2500}{0.00}
\pndef{e16/layeredav/lam0.0005/reset/norm2500sd}{0.00}
\pndef{e16/layeredav/lam0.0005/reset/norm5000}{0.00}
\pndef{e16/layeredav/lam0.0005/reset/norm5000sd}{0.00}
\pndef{e16/layeredav/lam0.0005/reset/p1end}{17.0}
\pndef{e16/layeredav/lam0.0005/reset/p1endsd}{1.0}
\pndef{e16/layeredav/lam0.0005/reset/steps}{9360}
}
    {\typeout{WARNING: generated/numbers.tex missing}}

\newcommand{\sref}[1]{%
    \ifcsname sref@#1\endcsname
        \csname sref@#1\endcsname
    \else
        \textcolor{red}{\textbf{S??}}%
    \fi
}

\IfFileExists{generated/supp_refs.tex}
    {
\expandafter\def\csname sref@app:audit\endcsname{S14}
\expandafter\def\csname sref@app:cglb\endcsname{S12}
\expandafter\def\csname sref@app:cifar10\endcsname{S10}
\expandafter\def\csname sref@app:cilbias\endcsname{S7}
\expandafter\def\csname sref@app:e10\endcsname{S9}
\expandafter\def\csname sref@app:e12\endcsname{S11}
\expandafter\def\csname sref@app:length\endcsname{S5}
\expandafter\def\csname sref@app:lr\endcsname{S6}
\expandafter\def\csname sref@app:protocol\endcsname{S3}
\expandafter\def\csname sref@app:repro\endcsname{S2}
\expandafter\def\csname sref@app:seeds\endcsname{S8}
\expandafter\def\csname sref@app:stats\endcsname{S4}
\expandafter\def\csname sref@app:vit\endcsname{S13}
\expandafter\def\csname sref@sup:prop\endcsname{S1}
\expandafter\def\csname sref@tab:cilbias\endcsname{S5}
\expandafter\def\csname sref@tab:e10all\endcsname{S7}
\expandafter\def\csname sref@tab:e12\endcsname{S9}
\expandafter\def\csname sref@tab:evidence\endcsname{S1}
\expandafter\def\csname sref@tab:ewc\endcsname{S3}
\expandafter\def\csname sref@tab:length\endcsname{S2}
\expandafter\def\csname sref@tab:lr\endcsname{S4}
\expandafter\def\csname sref@tab:seeds\endcsname{S6}
\expandafter\def\csname sref@tab:vitsweep\endcsname{S10}
}{}

\newcommand{\gentab}[1]{%
    \IfFileExists{generated/#1}
        {\adjustbox{max width=\textwidth}{\input{generated/#1}}}
        {\textcolor{red}{\texttt{??table \detokenize{#1}}}}%
}

\begin{document}

\title{Coupled Weight Decay Inflates Forgetting in Continual Learning}

\author{
Motaz Sabri\\
Independent Researcher\\
Tokyo, Japan
}

\date{}

\maketitle

\begin{abstract}
In PyTorch, \texttt{Adam(weight\_decay=$\lambda$)} adds $\lambda\mathbf{w}$ to the gradient before Adam's
per-parameter normalisation (coupled decay), whereas \texttt{AdamW} applies the decay after it. We show that in
continual learning this one-argument difference changes measured forgetting by more than the gap between many
methods. On 20-task Split CIFAR-100 with ResNet-18, coupled decay at $\lambda=10^{-4}$ lowers final accuracy
relative to AdamW by \pn{e13d/cifar100-20t/er/shared/adaml21e-4-vs-adamw0.05/acc/diff} points for experience
replay and \pn{e13d/cifar100-20t/lwf/shared/adaml21e-4-vs-adamw0.05/acc/diff} for LwF over ten seeds. The gap
survives per-optimiser learning-rate tuning, is larger in class-incremental learning, and persists when Adam's
state is kept across tasks. We derive and test the main mechanism: parameters that receive a zero
gradient, such as the output rows of past and future tasks in a shared head, are driven to zero at a rate set by
the learning rate rather than by $\lambda$. With a frozen pretrained ViT, whose features cannot change, this alone
lowers task-incremental accuracy from \pn{e14/frozen-cifar100-10t/uniform/adam0/shared/acc}\% to
\pn{e14/frozen-cifar100-10t/uniform/adaml21e-4/shared/acc}\%, and restoring the rows recovers it. When the
optimiser state is kept, erasure is delayed by a number of steps that we derive and confirm (median measured over
predicted half-life \pn{e16/layeredav/lam0.0001/keep/mop}). Decay on gradient-silent backbone
parameters may explain part of the extra feature loss, and only at the largest $\lambda$. In the CGLB graph benchmark, its default coupled decay
costs the unprotected baseline \pn{cglb2d/bare/default-vs-nodecay/ap/diff} points, mostly
through parameters that do receive gradients. We recommend decoupled decay, \texttt{None} gradients for inactive
parameters, and reporting linear-probe accuracy alongside head accuracy.
\end{abstract}

\noindent
\textbf{Keywords:}
Continual learning; Catastrophic forgetting; Weight decay;
Adam; AdamW; Optimisation; Evaluation protocols

\vspace{1em}

\section{Introduction}
\label{sec:intro}

Continual-learning papers compare methods under protocols that fix the architecture, the data stream and the
training budget, and attribute differences in forgetting to the method. The optimiser is usually treated as a
detail. One detail matters more than it appears. PyTorch's \texttt{torch.optim.Adam} accepts a
\texttt{weight\_decay} argument that implements \emph{coupled} L2 regularisation: $\lambda\mathbf{w}$ is added to
the gradient and the sum is normalised by Adam's second-moment estimate. \texttt{torch.optim.AdamW} implements
\emph{decoupled} decay, applied after the normalised step \citep{loshchilov2019adamw}. In i.i.d.\ training the
difference affects generalisation and tuning \citep{loshchilov2019adamw,zhang2019three,kosson2024rotational}. In
continual learning it does something more direct: it erases what the current task stops using.

When a parameter's task gradient is zero or much smaller than $\lambda|w|$, its coupled gradient is essentially
$\lambda w$, and Adam's normalisation turns it into a step of size close to the learning rate $\eta$ toward zero,
however small $\lambda$ is (Proposition~\ref{prop:silent}). A continual learner has many such parameters: the
output rows of past and future tasks in a shared head whose logits are sliced per task, and backbone parameters
that the current task barely uses. Under SGD or AdamW the same parameters shrink by a factor proportional to
$\lambda$, which is negligible at common settings.

Our contributions are as follows.
\begin{enumerate}[leftmargin=*,itemsep=1pt]
\item \textbf{The cost on a standard benchmark} (Section~\ref{sec:benchmark}). On 20-task Split CIFAR-100 with
ResNet-18, \texttt{Adam(weight\_decay=1e-4)} lowers the final accuracy of experience replay from
\pn{e13/cifar100-20t/er/adamw0.05/shared/acc}\% (AdamW) to \pn{e13/cifar100-20t/er/adaml21e-4/shared/acc}\% and of
LwF from \pn{e13/cifar100-20t/lwf/adamw0.05/shared/acc}\% to \pn{e13/cifar100-20t/lwf/adaml21e-4/shared/acc}\%, in
every one of ten seeds. The gap survives per-optimiser learning-rate tuning and is larger in class-incremental
learning.
\item \textbf{Pretrained backbones} (Section~\ref{sec:vit}). With an ImageNet-pretrained ViT-S/16, coupled decay
costs \pn{e14d/finetune-cifar100-10t/er/shared/adaml21e-4-vs-adamw0.05/acc/diff} points with replay and
\pn{e14d/finetune-cifar100-10t/uniform/shared/adaml21e-4-vs-adamw0.05/acc/diff} without protection. With the
backbone frozen, it alone lowers accuracy from \pn{e14/frozen-cifar100-10t/uniform/adam0/shared/acc}\% to
\pn{e14/frozen-cifar100-10t/uniform/adaml21e-4/shared/acc}\%.
\item \textbf{Head erasure, demonstrated and timed} (Section~\ref{sec:head}). Old output rows with zero-tensor
gradients are driven to zero, and restoring them brings the old task back; rows of future tasks are erased before
their task begins. When Adam's state is kept across tasks, erasure starts after a delay that we derive and confirm
element by element.
\item \textbf{The backbone} (Section~\ref{sec:backbone}). In ResNet-18 at $\lambda=10^{-3}$, masking the decay on
gradient-silent parameters removes about half of the extra feature loss, narrowly missing the decision rule we fixed
in advance; at smaller $\lambda$ it removes little.
\item \textbf{Published code} (Section~\ref{sec:audit}). In the CGLB graph benchmark \citep{zhang2022cglb}, its
default coupled decay lowers the unprotected baseline from \pn{cglb2/bare/nodecay/ap}\% to
\pn{cglb2/bare/default/ap}\% over five seeds, there mostly through parameters that do receive gradients. A scan
of public continual-learning code finds coupled Adam decay at $\lambda\ge10^{-4}$ in \pn{audit/confirmedmain}
repositories.
\end{enumerate}

Equal coefficients do not mean equal strengths in Adam and AdamW, so the gap between them at their usual settings
is not by itself evidence for a mechanism. Our causal claims rest on interventions that keep the optimiser and
$\lambda$ fixed and change only which parameters the decay reaches or what state they are in
(Section~\ref{sec:strength}). Rankings of methods are not overturned in general: head and probe rankings agree
broadly (Spearman $\rho=\pn{e13rank/cifar100-20t/shared/rho}$), and the most widely used libraries avoid the
problem by default. What we show is that one optimiser argument changes measured forgetting by more than the gap
between many methods, that it is rarely reported, and that it is easy to fix (Section~\ref{sec:recs}).

Work on loss of plasticity \citep{ash2020warm,lyle2023understanding,kumar2023regenerative,sokar2023dormant,dohare2024loss}
usually treats weight decay as a remedy, and work on decay in i.i.d.\ training compares its coupled and decoupled
forms for generalisation and tuning. Our point lies between the two: where many parameters receive no gradient for
long stretches, the coupled form under Adam becomes a source of forgetting in its own right.

\section{Background and related work}
\label{sec:background}

\paragraph{Coupled and decoupled decay} With gradient $\mathbf{g}_t=\nabla L(\mathbf{w}_t)$, Adam
\citep{kingma2015adam} with coupled L2 regularisation uses $\tilde{\mathbf{g}}_t=\mathbf{g}_t+\lambda\mathbf{w}_t$
in both moment estimates,
\begin{equation}
\mathbf{m}_t=\beta_1\mathbf{m}_{t-1}+(1-\beta_1)\tilde{\mathbf{g}}_t,\quad
\mathbf{v}_t=\beta_2\mathbf{v}_{t-1}+(1-\beta_2)\tilde{\mathbf{g}}_t^{2},\quad
\mathbf{w}_{t+1}=\mathbf{w}_t-\eta\,\frac{\hat{\mathbf{m}}_t}{\sqrt{\hat{\mathbf{v}}_t}+\epsilon},
\label{eq:adam}
\end{equation}
which is what \texttt{torch.optim.Adam(weight\_decay=$\lambda$)} computes. AdamW instead updates
$\mathbf{w}_{t+1}=(1-\eta\lambda)\mathbf{w}_t-\eta\,\hat{\mathbf{m}}_t/(\sqrt{\hat{\mathbf{v}}_t}+\epsilon)$
with moments of $\mathbf{g}_t$ alone \citep{loshchilov2019adamw}; in PyTorch the per-step shrink factor is
$\eta\lambda$, which for $\eta=10^{-3}$ and $\lambda=0.05$ is $5\times10^{-5}$.
Weight decay interacts with normalisation layers \citep{vanlaarhoven2017l2,zhang2019three}, and under coupled
L2 Adam the equilibrium norm of each neuron depends on its gradient magnitude \citep{kosson2024rotational}.

\paragraph{Silent parameters} We call an element \emph{silent} on an interval if its task gradient is small
relative to its decay term, $|g_s|\le\delta\lambda|w_s|$ with $\delta<1$; a row that receives a zero-tensor
gradient is the extreme case $\delta=0$. The informal claim that coupled Adam moves such an element toward zero by
about $\eta$ per step, whatever $\lambda$, is an approximation that needs conditions. Proposition~\ref{prop:silent}
states them for one element over a window $W=\{t-K+1,\dots,t\}$ of $K\ge1$ steps. Write
$M=\sum_{j<K}p_j|\tilde g_{t-j}|$ and $V=\sum_{j<K}q_j\tilde g_{t-j}^{2}$ for the window's contributions to the two
moments, with weights $p_j\propto\beta_1^{\,j}$ and $q_j\propto\beta_2^{\,j}$ normalised to sum to one over the
window; the \emph{history ratios}
$h_1=\beta_1^{K}|m_{t-K}|/\bigl((1-\beta_1^{K})M\bigr)$ and $h_2=\beta_2^{K}v_{t-K}/\bigl((1-\beta_2^{K})V\bigr)$
for what the moments still carry from before the window; and the \emph{bias factor}
$B=(1-\beta_1^{K})\sqrt{1-\beta_2^{\,t}}\,/\,\bigl((1-\beta_1^{\,t})\sqrt{1-\beta_2^{K}}\bigr)$.

\begin{proposition}[Coupled Adam on a silent element]
\label{prop:silent}
Fix one element updated by Eq.~\eqref{eq:adam} at step counter $t$, and a window $W$ of $K$ steps on which
\textup{(C1)} decay dominates, $|g_s|\le\delta\lambda|w_s|$ with $0\le\delta<1$, and $w_s\neq0$ keeps one sign; and
\textup{(C2)} the magnitude varies slowly, $\max_{W}|w_s|\le(1+\rho)\min_{W}|w_s|$. Let
$\kappa=(1+\rho)(1+\delta)/(1-\delta)$.
\begin{enumerate}[label=(\alph*),leftmargin=*,itemsep=1pt]
\item If $h_1<1$, the update moves the element toward zero, $\Delta w_t=-\operatorname{sign}(w_t)\,\eta R_t$, with
\[
\frac{B\,(1-h_1)}{\kappa\sqrt{1+h_2}}\cdot\frac{\sqrt{\hat v_t}}{\sqrt{\hat v_t}+\epsilon}
\;\le\;R_t\;\le\;\frac{B\,\kappa\,(1+h_1)}{\sqrt{1+h_2}} .
\]
\item If the optimiser was created at the start of the window ($t=K$, $m_0=v_0=0$), then $B=1$ and
$h_1=h_2=0$, so $\kappa^{-1}\sqrt{\hat v_t}/(\sqrt{\hat v_t}+\epsilon)\le R_t\le\kappa$. If in addition $g_s=0$ on the
window and $\epsilon=0$, the trajectory $(w_s)_{s\in W}$ is identical for every $\lambda>0$.
\end{enumerate}
\end{proposition}

The proof is in \ref{app:prop}. The approximation $|\Delta w_t|\approx\eta$ thus needs four things: decay
dominance ($\delta\ll1$, exact for zero-tensor gradients), forgotten history ($h_1,h_2\ll1$, exact after an
optimiser reset; when the state is kept, $h_2$ decays like $\beta_2^{K}$ from a value set by the element's old
gradients, which delays the regime by thousands of steps, Section~\ref{sec:state}), $B\approx1$, and
$\lambda|w|\gg\epsilon$. Part~(b) is the exact form of the claim that the erasure rate is set by $\eta$, not by
$\lambda$. Near zero, (C2) fails and the element approaches zero geometrically, so the total displacement over an
interval is bounded by a small multiple of $\sum_s\eta_s$, a learning-rate budget that does not involve $\lambda$:
for a 180-step task with a cosine schedule from $\eta=10^{-3}$ it is about 0.09, twice the initial scale of a
512-input linear layer's weights. Under AdamW, and under SGD with coupled decay, a silent element instead loses a
fraction of order $\lambda\sum_s\eta_s$ of its value, uniformly across elements, which preserves the direction of a
weight vector and so, for a linear head, its argmax. Supplementary Section~\sref{sup:prop} discusses each
condition and these other optimisers in detail.

\paragraph{Zero-tensor versus \texttt{None} gradients} PyTorch optimisers skip a parameter whose
\texttt{.grad} is \texttt{None} but apply weight decay to one whose gradient is a zero tensor. A shared output
layer whose logits are sliced per task (\texttt{out[:, a:b]}) gives every row a gradient tensor, zero outside
the slice, in every PyTorch version. Separate per-task heads that are not in the computational graph keep a
\texttt{None} gradient only if \texttt{zero\_grad(set\_to\_none=True)} is used, which became the default in
PyTorch~2.0; before that, \texttt{zero\_grad()} wrote zero tensors and inactive heads were decayed too.

\paragraph{Related work} Learning rate, batch size and dropout change forgetting substantially
\citep{mirzadeh2020understanding}, and how hyperparameters are chosen changes how methods rank
\citep{cha2024hyperparameters}. Linear probes show that the head can understate what representations retain
\citep{davari2022probing,anthes2023diagnosing,kim2025representational}; \citet{anthes2023diagnosing} attribute much
apparent forgetting to misalignment between readout and features, and \citet{kim2026threeinterface} show for language
backbones that the trained head, a refit probe and a classifier-free diagnostic give different verdicts on the same
run, and that retuning the head alone recovers most of the gap. Our decomposition (Section~\ref{sec:setup}) separates
similar terms and adds one that the optimiser creates: erasure of the readout itself, measured by restoring the old
rows, with interventions that identify its cause. Adam itself is not a neutral component in continual learning:
\citet{hu2026hidden} show that its second-moment normalisation can neutralise gradient-projection and related methods, and
\citet{kang2024longtail} find that carrying its second moments across tasks reduces forgetting, consistent with our
kept-state results (Section~\ref{sec:state}). Weight decay is usually discussed in continual learning as a deliberate
tool: a remedy for plasticity loss \citep{lyle2024disentangling,kumar2023regenerative}, or, in FADE
\citep{ramesh2026fade}, a per-parameter forgetting rate learned online. We study its unintended effect in the coupled form
that \texttt{torch.optim.Adam(weight\_decay=$\lambda$)} implements. Recency bias of the classifier is a known
failure of class-incremental learning \citep{wu2019bic,hou2019lucir}. Dormant units \citep{sokar2023dormant,dohare2024loss}
are defined by activations; the silent parameters we study are defined by gradients, and we do not equate the two.
Prompt-based methods on pretrained transformers \citep{wang2022l2p} typically train a small module on a frozen
backbone, the setting in which head erasure appears in isolation (Section~\ref{sec:vit}). We use EWC
\citep{kirkpatrick2017ewc}, LwF \citep{li2017lwf}, experience replay \citep{chaudhry2019tiny} and DER
\citep{buzzega2020der}, and refer to Mammoth \citep{boschini2022derverse}, Avalanche \citep{lomonaco2021avalanche},
PyCIL \citep{zhou2023pycil} and CGLB \citep{zhang2022cglb}.

\section{Setup and measurement}
\label{sec:setup}

\paragraph{Benchmark (E13)} Split CIFAR-100 \citep{krizhevsky2009cifar}, 5 classes per task, 20 tasks (the first 5
or 10 for the length sweep), with ResNet-18 \citep{he2016resnet} for $32\times32$ inputs trained from scratch,
10 epochs per task, batch size 128, standard crop and flip. Methods: fine-tuning without protection, experience
replay (ER; reservoir buffer of 2000, replay batch 32), EWC ($\lambda_{\rm EWC}=100$), LwF and DER. Optimisers: SGD
($\eta=0.05$, momentum 0.9, $\lambda=10^{-4}$), Adam without decay, Adam + coupled L2 and AdamW, all Adam variants
with $\eta=10^{-3}$ unless stated, and a cosine schedule within each task. By default a new optimiser is created
for every task; Section~\ref{sec:state} keeps one for the run. The default scenario is task-incremental with one
shared 100-way output layer whose logits are sliced to the current task's classes (\emph{shared}); separate
per-task heads and a class-incremental variant (Section~\ref{sec:cil}) are alternatives. The linear probe for a
task is a logistic regression on layer-4 features, fit on 2500 of its training examples and scored on its test set.

\paragraph{Pretrained transformer (E14)} ViT-S/16 \citep{dosovitskiy2021vit} pretrained on ImageNet-21k and
fine-tuned on ImageNet-1k \citep{wightman2019timm,steiner2022augreg}, on 10-task Split CIFAR-100 at $224\times224$,
with a shared head sliced per task. Two regimes: \emph{full fine-tuning} (3 epochs per task, $\eta=10^{-4}$) and a
\emph{frozen backbone}, where only the head is trained on cached features (10 epochs per task, $\eta=10^{-3}$). In
the frozen regime any change in a task's accuracy after the task ends is a change in the head.

\paragraph{Two-phase protocol (E10, E12, E16)} To isolate mechanisms we train on one task (Phase~1), then on a
second (Phase~2) under different optimisers, and measure Phase-1 performance. E10 uses a four-block CNN
(LayeredNet) on CIFAR-10 animals then vehicles, a convolution--attention hybrid (HybridNet) on the two halves of
CIFAR-10, and ResNet-18 on the two halves of CIFAR-100; E12 uses ResNet-18 and LayeredNet; E16 keeps Adam's state
across the switch and logs every element of the old head rows for about 9{,}400 steps at constant $\eta$. Full
protocols are in Supplementary Section~\sref{app:protocol}.

\paragraph{Decomposing forgetting} For a past task we measure (a) accuracy with the end-of-run head, which papers
report; (b) accuracy with the task's head rows restored to their values at the end of that task (\emph{restored
head}); and (c) accuracy of a linear probe refit on the final features (\emph{probe}). Then
\begin{equation}
\underbrace{\text{(b)}-\text{(a)}}_{\text{head erasure}},\qquad
\underbrace{\text{(c)}-\text{(b)}}_{\text{head/feature misfit}},\qquad
\underbrace{\text{probe at task end}-\text{(c)}}_{\text{feature loss}}
\label{eq:decomp}
\end{equation}
add up to the forgetting measured with the head, up to the small difference between probe and head at task end.
The \emph{old-head norm ratio} is the norm of a task's head rows at the end of the run over their norm at the end of
that task.

\paragraph{Statistics and reproducibility} Cells report mean $\pm$ s.d.\ over seeds (3 to 10; Supplementary
Section~\sref{app:stats}). A paired comparison reports the mean difference over common seeds, its 95\%
$t$-interval and the number of seeds in which the first configuration is ahead, and we say that an experiment
\emph{shows} an effect only when the interval excludes zero. All runs use deterministic kernels and one software
environment, in which they reproduce bit-for-bit, and every number in the paper is generated from the released
result files (Supplementary Section~\sref{app:repro}).

\section{The cost on standard benchmarks}
\label{sec:benchmark}

\begin{table}[t]
\centering
\caption{20-task Split CIFAR-100, ResNet-18, task-incremental, shared head (mean $\pm$ s.d.\ over seeds, \%;
\pn{e13/cifar100-20t/uniform/sgd1e-4/shared/n} seeds per cell, \pn{e13/cifar100-20t/er/adaml21e-4/shared/n} for ER
and LwF with Adam, Adam + L2 $10^{-4}$ and AdamW). Top: final average accuracy with the trained head. Bottom:
linear probe refit on the final features for each task.}
\label{tab:benchmark}
\small\setlength{\tabcolsep}{4pt}
\begin{tabular}{lccccc}
\toprule
 & SGD, $\lambda{=}10^{-4}$ & Adam, no decay & Adam + L2 $10^{-4}$ & Adam + L2 $5{\times}10^{-4}$ & AdamW 0.05 \\
\midrule
\multicolumn{6}{l}{\emph{Final average accuracy, task-IL, trained head}} \\
Fine-tune & \pn{e13/cifar100-20t/uniform/sgd1e-4/shared/acc}\,{\scriptsize$\pm$\pn{e13/cifar100-20t/uniform/sgd1e-4/shared/accsd}} & \pn{e13/cifar100-20t/uniform/adam0/shared/acc}\,{\scriptsize$\pm$\pn{e13/cifar100-20t/uniform/adam0/shared/accsd}} & \pn{e13/cifar100-20t/uniform/adaml21e-4/shared/acc}\,{\scriptsize$\pm$\pn{e13/cifar100-20t/uniform/adaml21e-4/shared/accsd}} & \pn{e13/cifar100-20t/uniform/adaml25e-4/shared/acc}\,{\scriptsize$\pm$\pn{e13/cifar100-20t/uniform/adaml25e-4/shared/accsd}} & \pn{e13/cifar100-20t/uniform/adamw0.05/shared/acc}\,{\scriptsize$\pm$\pn{e13/cifar100-20t/uniform/adamw0.05/shared/accsd}} \\
ER & \pn{e13/cifar100-20t/er/sgd1e-4/shared/acc}\,{\scriptsize$\pm$\pn{e13/cifar100-20t/er/sgd1e-4/shared/accsd}} & \pn{e13/cifar100-20t/er/adam0/shared/acc}\,{\scriptsize$\pm$\pn{e13/cifar100-20t/er/adam0/shared/accsd}} & \pn{e13/cifar100-20t/er/adaml21e-4/shared/acc}\,{\scriptsize$\pm$\pn{e13/cifar100-20t/er/adaml21e-4/shared/accsd}} & \pn{e13/cifar100-20t/er/adaml25e-4/shared/acc}\,{\scriptsize$\pm$\pn{e13/cifar100-20t/er/adaml25e-4/shared/accsd}} & \pn{e13/cifar100-20t/er/adamw0.05/shared/acc}\,{\scriptsize$\pm$\pn{e13/cifar100-20t/er/adamw0.05/shared/accsd}} \\
EWC & \pn{e13/cifar100-20t/ewcl100/sgd1e-4/shared/acc}\,{\scriptsize$\pm$\pn{e13/cifar100-20t/ewcl100/sgd1e-4/shared/accsd}} & \pn{e13/cifar100-20t/ewcl100/adam0/shared/acc}\,{\scriptsize$\pm$\pn{e13/cifar100-20t/ewcl100/adam0/shared/accsd}} & \pn{e13/cifar100-20t/ewcl100/adaml21e-4/shared/acc}\,{\scriptsize$\pm$\pn{e13/cifar100-20t/ewcl100/adaml21e-4/shared/accsd}} & \pn{e13/cifar100-20t/ewcl100/adaml25e-4/shared/acc}\,{\scriptsize$\pm$\pn{e13/cifar100-20t/ewcl100/adaml25e-4/shared/accsd}} & \pn{e13/cifar100-20t/ewcl100/adamw0.05/shared/acc}\,{\scriptsize$\pm$\pn{e13/cifar100-20t/ewcl100/adamw0.05/shared/accsd}} \\
LwF & \pn{e13/cifar100-20t/lwf/sgd1e-4/shared/acc}\,{\scriptsize$\pm$\pn{e13/cifar100-20t/lwf/sgd1e-4/shared/accsd}} & \pn{e13/cifar100-20t/lwf/adam0/shared/acc}\,{\scriptsize$\pm$\pn{e13/cifar100-20t/lwf/adam0/shared/accsd}} & \pn{e13/cifar100-20t/lwf/adaml21e-4/shared/acc}\,{\scriptsize$\pm$\pn{e13/cifar100-20t/lwf/adaml21e-4/shared/accsd}} & \pn{e13/cifar100-20t/lwf/adaml25e-4/shared/acc}\,{\scriptsize$\pm$\pn{e13/cifar100-20t/lwf/adaml25e-4/shared/accsd}} & \pn{e13/cifar100-20t/lwf/adamw0.05/shared/acc}\,{\scriptsize$\pm$\pn{e13/cifar100-20t/lwf/adamw0.05/shared/accsd}} \\
DER & \pn{e13/cifar100-20t/der/sgd1e-4/shared/acc}\,{\scriptsize$\pm$\pn{e13/cifar100-20t/der/sgd1e-4/shared/accsd}} & \pn{e13/cifar100-20t/der/adam0/shared/acc}\,{\scriptsize$\pm$\pn{e13/cifar100-20t/der/adam0/shared/accsd}} & \pn{e13/cifar100-20t/der/adaml21e-4/shared/acc}\,{\scriptsize$\pm$\pn{e13/cifar100-20t/der/adaml21e-4/shared/accsd}} & \pn{e13/cifar100-20t/der/adaml25e-4/shared/acc}\,{\scriptsize$\pm$\pn{e13/cifar100-20t/der/adaml25e-4/shared/accsd}} & \pn{e13/cifar100-20t/der/adamw0.05/shared/acc}\,{\scriptsize$\pm$\pn{e13/cifar100-20t/der/adamw0.05/shared/accsd}} \\
\midrule
\multicolumn{6}{l}{\emph{Linear probe on final features (head refit per task)}} \\
Fine-tune & \pn{e13/cifar100-20t/uniform/sgd1e-4/shared/probe}\,{\scriptsize$\pm$\pn{e13/cifar100-20t/uniform/sgd1e-4/shared/probesd}} & \pn{e13/cifar100-20t/uniform/adam0/shared/probe}\,{\scriptsize$\pm$\pn{e13/cifar100-20t/uniform/adam0/shared/probesd}} & \pn{e13/cifar100-20t/uniform/adaml21e-4/shared/probe}\,{\scriptsize$\pm$\pn{e13/cifar100-20t/uniform/adaml21e-4/shared/probesd}} & \pn{e13/cifar100-20t/uniform/adaml25e-4/shared/probe}\,{\scriptsize$\pm$\pn{e13/cifar100-20t/uniform/adaml25e-4/shared/probesd}} & \pn{e13/cifar100-20t/uniform/adamw0.05/shared/probe}\,{\scriptsize$\pm$\pn{e13/cifar100-20t/uniform/adamw0.05/shared/probesd}} \\
ER & \pn{e13/cifar100-20t/er/sgd1e-4/shared/probe}\,{\scriptsize$\pm$\pn{e13/cifar100-20t/er/sgd1e-4/shared/probesd}} & \pn{e13/cifar100-20t/er/adam0/shared/probe}\,{\scriptsize$\pm$\pn{e13/cifar100-20t/er/adam0/shared/probesd}} & \pn{e13/cifar100-20t/er/adaml21e-4/shared/probe}\,{\scriptsize$\pm$\pn{e13/cifar100-20t/er/adaml21e-4/shared/probesd}} & \pn{e13/cifar100-20t/er/adaml25e-4/shared/probe}\,{\scriptsize$\pm$\pn{e13/cifar100-20t/er/adaml25e-4/shared/probesd}} & \pn{e13/cifar100-20t/er/adamw0.05/shared/probe}\,{\scriptsize$\pm$\pn{e13/cifar100-20t/er/adamw0.05/shared/probesd}} \\
EWC & \pn{e13/cifar100-20t/ewcl100/sgd1e-4/shared/probe}\,{\scriptsize$\pm$\pn{e13/cifar100-20t/ewcl100/sgd1e-4/shared/probesd}} & \pn{e13/cifar100-20t/ewcl100/adam0/shared/probe}\,{\scriptsize$\pm$\pn{e13/cifar100-20t/ewcl100/adam0/shared/probesd}} & \pn{e13/cifar100-20t/ewcl100/adaml21e-4/shared/probe}\,{\scriptsize$\pm$\pn{e13/cifar100-20t/ewcl100/adaml21e-4/shared/probesd}} & \pn{e13/cifar100-20t/ewcl100/adaml25e-4/shared/probe}\,{\scriptsize$\pm$\pn{e13/cifar100-20t/ewcl100/adaml25e-4/shared/probesd}} & \pn{e13/cifar100-20t/ewcl100/adamw0.05/shared/probe}\,{\scriptsize$\pm$\pn{e13/cifar100-20t/ewcl100/adamw0.05/shared/probesd}} \\
LwF & \pn{e13/cifar100-20t/lwf/sgd1e-4/shared/probe}\,{\scriptsize$\pm$\pn{e13/cifar100-20t/lwf/sgd1e-4/shared/probesd}} & \pn{e13/cifar100-20t/lwf/adam0/shared/probe}\,{\scriptsize$\pm$\pn{e13/cifar100-20t/lwf/adam0/shared/probesd}} & \pn{e13/cifar100-20t/lwf/adaml21e-4/shared/probe}\,{\scriptsize$\pm$\pn{e13/cifar100-20t/lwf/adaml21e-4/shared/probesd}} & \pn{e13/cifar100-20t/lwf/adaml25e-4/shared/probe}\,{\scriptsize$\pm$\pn{e13/cifar100-20t/lwf/adaml25e-4/shared/probesd}} & \pn{e13/cifar100-20t/lwf/adamw0.05/shared/probe}\,{\scriptsize$\pm$\pn{e13/cifar100-20t/lwf/adamw0.05/shared/probesd}} \\
DER & \pn{e13/cifar100-20t/der/sgd1e-4/shared/probe}\,{\scriptsize$\pm$\pn{e13/cifar100-20t/der/sgd1e-4/shared/probesd}} & \pn{e13/cifar100-20t/der/adam0/shared/probe}\,{\scriptsize$\pm$\pn{e13/cifar100-20t/der/adam0/shared/probesd}} & \pn{e13/cifar100-20t/der/adaml21e-4/shared/probe}\,{\scriptsize$\pm$\pn{e13/cifar100-20t/der/adaml21e-4/shared/probesd}} & \pn{e13/cifar100-20t/der/adaml25e-4/shared/probe}\,{\scriptsize$\pm$\pn{e13/cifar100-20t/der/adaml25e-4/shared/probesd}} & \pn{e13/cifar100-20t/der/adamw0.05/shared/probe}\,{\scriptsize$\pm$\pn{e13/cifar100-20t/der/adamw0.05/shared/probesd}} \\
\bottomrule
\end{tabular}

\end{table}

Table~\ref{tab:benchmark} shows the main result. Coupled decay at $\lambda=10^{-4}$, a common default, costs
every method. Relative to AdamW at $\lambda=0.05$, final accuracy drops by
\pn{e13d/cifar100-20t/er/shared/adaml21e-4-vs-adamw0.05/acc/diff} points for ER (95\% CI
\pn{e13d/cifar100-20t/er/shared/adaml21e-4-vs-adamw0.05/acc/ci}, coupled decay ahead in
\pn{e13d/cifar100-20t/er/shared/adaml21e-4-vs-adamw0.05/acc/wins} seeds),
\pn{e13d/cifar100-20t/der/shared/adaml21e-4-vs-adamw0.05/acc/diff} for DER,
\pn{e13d/cifar100-20t/ewcl100/shared/adaml21e-4-vs-adamw0.05/acc/diff} for EWC and
\pn{e13d/cifar100-20t/lwf/shared/adaml21e-4-vs-adamw0.05/acc/diff} for LwF (CI
\pn{e13d/cifar100-20t/lwf/shared/adaml21e-4-vs-adamw0.05/acc/ci}), larger than the gaps between several of the
methods. AdamW at $\lambda=0.05$ and Adam without decay differ by
\pn{e13d/cifar100-20t/er/shared/adamw0.05-vs-adam0/acc/diff} points for ER and
\pn{e13d/cifar100-20t/lwf/shared/adamw0.05-vs-adam0/acc/diff} for LwF. SGD, shown for reference, has different
dynamics: it is far better without protection and worse with EWC, so we use AdamW and Adam without decay as the
controls.

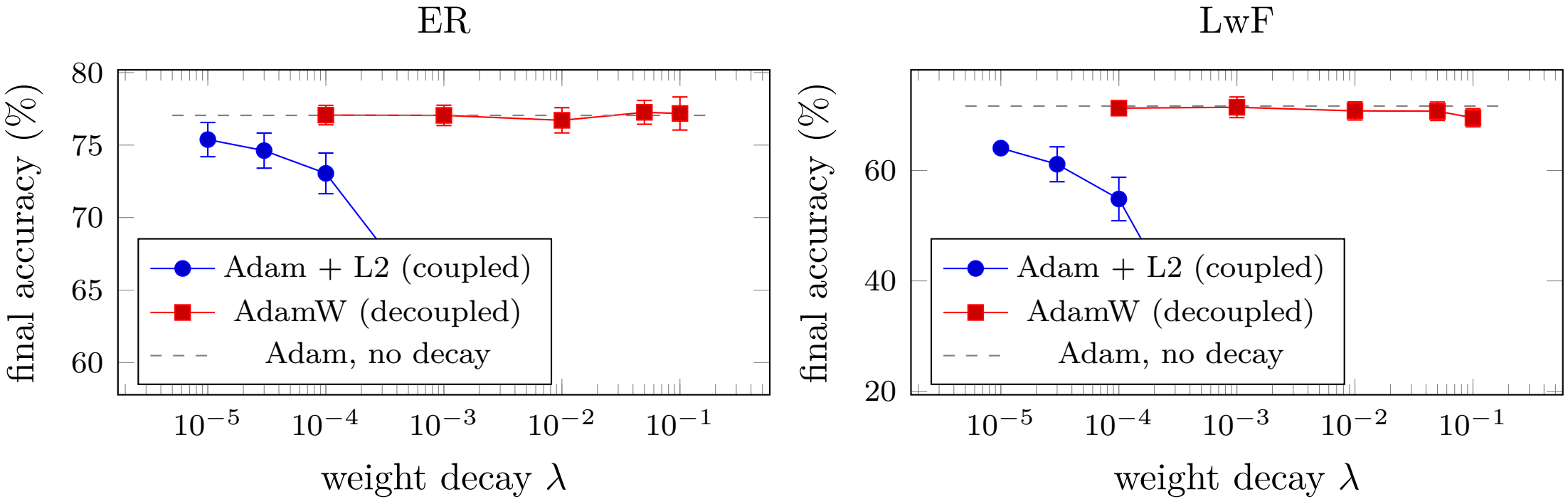
\begin{figure}[t]
\centering
\IfFileExists{generated/fig_decay.tex}{\begin{tikzpicture}
\begin{semilogxaxis}[width=0.48\linewidth,height=4.6cm,title={ER},xlabel={weight decay $\lambda$},ylabel={final accuracy (\%)},legend style={font=\scriptsize,at={(0.03,0.03)},anchor=south west},tick label style={font=\scriptsize},label style={font=\small},title style={font=\small}]
\addplot+[mark=*,error bars/.cd,y dir=both,y explicit] coordinates {(1e-05,75.38) +- (0,1.18) (3e-05,74.62) +- (0,1.21) (0.0001,73.05) +- (0,1.40) (0.0005,65.68) +- (0,1.17) (0.001,60.36) +- (0,0.71)};
\addlegendentry{Adam + L2 (coupled)}
\addplot+[mark=square*,error bars/.cd,y dir=both,y explicit] coordinates {(0.0001,77.07) +- (0,0.67) (0.001,77.05) +- (0,0.70) (0.01,76.71) +- (0,0.87) (0.05,77.26) +- (0,0.82) (0.1,77.18) +- (0,1.14)};
\addlegendentry{AdamW (decoupled)}
\addplot[dashed,gray,domain=5e-06:0.2] {77.05};
\addlegendentry{Adam, no decay}
\end{semilogxaxis}
\end{tikzpicture}
\begin{tikzpicture}
\begin{semilogxaxis}[width=0.48\linewidth,height=4.6cm,title={LwF},xlabel={weight decay $\lambda$},ylabel={final accuracy (\%)},legend style={font=\scriptsize,at={(0.03,0.03)},anchor=south west},tick label style={font=\scriptsize},label style={font=\small},title style={font=\small}]
\addplot+[mark=*,error bars/.cd,y dir=both,y explicit] coordinates {(1e-05,64.04) +- (0,0.55) (3e-05,61.12) +- (0,3.16) (0.0001,54.83) +- (0,3.93) (0.0005,28.11) +- (0,3.62) (0.001,24.97) +- (0,0.69)};
\addlegendentry{Adam + L2 (coupled)}
\addplot+[mark=square*,error bars/.cd,y dir=both,y explicit] coordinates {(0.0001,71.28) +- (0,0.92) (0.001,71.44) +- (0,1.87) (0.01,70.79) +- (0,1.65) (0.05,70.73) +- (0,1.67) (0.1,69.54) +- (0,1.64)};
\addlegendentry{AdamW (decoupled)}
\addplot[dashed,gray,domain=5e-06:0.2] {71.65};
\addlegendentry{Adam, no decay}
\end{semilogxaxis}
\end{tikzpicture}}{\textcolor{red}{\textbf{??figure fig\_decay.tex}}}
\caption{Final accuracy on 20-task Split CIFAR-100 (shared head) against the weight-decay coefficient, for
coupled decay (Adam + L2) and decoupled decay (AdamW); error bars are one s.d.\ over seeds. Dashed: Adam
without decay. In PyTorch, AdamW's per-step shrink factor is $\eta\lambda$, so its $\lambda$ is not comparable
with the coupled one.}
\label{fig:decay}
\end{figure}

\paragraph{Decay strength} Because PyTorch's AdamW shrinks weights by $\eta\lambda$ per step, equal values
of $\lambda$ mean very different strengths, so Figure~\ref{fig:decay} sweeps each form over its own range. Coupled
decay costs accuracy at every $\lambda$ we tried, from
\pn{e13d/cifar100-20t/er/shared/adaml21e-5-vs-adam0/acc/diff} points for ER at $10^{-5}$ (relative to Adam without
decay) to \pn{e13d/cifar100-20t/er/shared/adaml21e-3-vs-adam0/acc/diff} at $10^{-3}$, and from
\pn{e13d/cifar100-20t/lwf/shared/adaml21e-5-vs-adam0/acc/diff} to
\pn{e13d/cifar100-20t/lwf/shared/adaml21e-3-vs-adam0/acc/diff} for LwF. AdamW from $10^{-4}$ to $0.1$ stays within
about a point of Adam without decay for both.

\paragraph{Learning, forgetting and features} For ER at $\lambda=10^{-4}$, accuracy on each task right after
learning it falls from \pn{e13/cifar100-20t/er/adamw0.05/shared/jl}\% to \pn{e13/cifar100-20t/er/adaml21e-4/shared/jl}\%,
and the average drop from there to the end of the run rises from \pn{e13/cifar100-20t/er/adamw0.05/shared/drop} to
\pn{e13/cifar100-20t/er/adaml21e-4/shared/drop} points: both plasticity and stability suffer. The linear probe
(bottom of Table~\ref{tab:benchmark}) moves less than the head for the replay and regularisation methods, so much
of the cost is in the readout. Without protection the probe gap is large,
\pn{e13d/cifar100-20t/uniform/shared/adaml21e-4-vs-adamw0.05/probe/diff} points, which Section~\ref{sec:future}
traces to the pre-erasure of future heads.

\subsection{Coupled versus decoupled, or different strengths?}
\label{sec:strength}

No single number makes the two forms equally strong. AdamW removes the fraction $\eta\lambda$ of every element
per step; coupled Adam barely affects elements with large gradients and moves silent ones by about $\eta$
whatever $\lambda$ is (Proposition~\ref{prop:silent}). The distinction is structural, and the evidence for it does
not rest on the Adam--AdamW gap alone. First, no AdamW strength in Figure~\ref{fig:decay} reproduces the coupled
cost, and no coupled strength avoids it. Second, both forms are compared with Adam without decay, which involves
no strength choice. Third, learning rates are tuned per optimiser (Section~\ref{sec:lr}). Fourth, and carrying the
causal argument, interventions hold the optimiser and $\lambda$ fixed: restoring or re-initialising head rows
(Sections~\ref{sec:head} and~\ref{sec:future}), masking the decay on silent elements (Section~\ref{sec:backbone}),
keeping versus resetting Adam's state (Section~\ref{sec:state}), freezing a pretrained backbone
(Section~\ref{sec:vit}), and removing or masking the decay in CGLB's own runs (Section~\ref{sec:audit}).

\subsection{The gap is not an untuned learning rate}
\label{sec:lr}

We reran fine-tuning, ER and LwF with Adam learning rates from $10^{-4}$ to $10^{-2}$ (five seeds each) and chose
each optimiser's rate on held-out training data (Supplementary Table~\sref{tab:lr}). At their own best rates,
coupled decay still loses \pn{e13lr/cifar100-20t/er/shared/adaml21e-4-vs-adamw0.05/best/diff} points for ER
(CI \pn{e13lr/cifar100-20t/er/shared/adaml21e-4-vs-adamw0.05/best/ci}),
\pn{e13lr/cifar100-20t/lwf/shared/adaml21e-4-vs-adamw0.05/best/diff} for LwF
(CI \pn{e13lr/cifar100-20t/lwf/shared/adaml21e-4-vs-adamw0.05/best/ci}) and
\pn{e13lr/cifar100-20t/uniform/shared/adaml21e-4-vs-adamw0.05/best/diff} without protection
(CI \pn{e13lr/cifar100-20t/uniform/shared/adaml21e-4-vs-adamw0.05/best/ci}). Coupled LwF peaks at the largest rate
tried, so a wider grid could narrow its gap; at that rate it is still
\pn{e13d/cifar100-20t-alr0.01/lwf/shared/adaml21e-4-vs-adamw0.05/acc/diff} points below AdamW at the same rate.

\subsection{Sequence length}
\label{sec:length}

On the first 5 and 10 tasks of the same stream (Supplementary Table~\sref{tab:length}), the cost for ER, DER and
EWC is roughly constant, while for LwF and for the probe without protection it grows with the number of tasks:
from \pn{e13d/cifar100-5t/lwf/shared/adaml21e-4-vs-adamw0.05/acc/diff} points at 5 tasks to
\pn{e13d/cifar100-20t/lwf/shared/adaml21e-4-vs-adamw0.05/acc/diff} at 20 for LwF, and from
\pn{e13d/cifar100-5t/uniform/shared/adaml21e-4-vs-adamw0.05/probe/diff} to
\pn{e13d/cifar100-20t/uniform/shared/adaml21e-4-vs-adamw0.05/probe/diff} for the probe, all with intervals that
exclude zero. Both depend on parameters that stay inactive for many tasks (Section~\ref{sec:future}). On short
sequences the cost is hard to see: on 5-task Split CIFAR-10 it is
\pn{e13d/cifar10-5t/er/shared/adaml21e-4-vs-adamw0.05/acc/diff} points for ER.

\subsection{Class-incremental learning}
\label{sec:cil}

\begin{table}[t]
\centering
\caption{Class-incremental 10-task Split CIFAR-100 (accuracy over all seen classes without task identity, \%;
\pn{e13/cifar100-10t-cil/er/adaml21e-4/shared/n} seeds for ER, \pn{e13/cifar100-10t-cil/der/adaml21e-4/shared/n} for
DER). \emph{With re-init}: the rows of each task's classes are re-initialised when the task starts. Old-row
norm: the norm of past classes' rows at the end relative to the end of their task (no erasure: values near or
above 1). DER is at the floor under every optimiser; see text.}
\label{tab:cil}
\small\setlength{\tabcolsep}{4pt}
\begin{tabular}{llcccc}
\toprule
Method & Optimizer & class-IL acc. & with re-init & probe & old-row norm \\
\midrule
ER & SGD, $\lambda{=}10^{-4}$ & \pn{e13/cifar100-10t-cil/er/sgd1e-4/shared/acc}\,{\scriptsize$\pm$\pn{e13/cifar100-10t-cil/er/sgd1e-4/shared/accsd}} & \pn{e13/cifar100-10t-cil/er/sgd1e-4/shared_reinit/acc}\,{\scriptsize$\pm$\pn{e13/cifar100-10t-cil/er/sgd1e-4/shared_reinit/accsd}} & \pn{e13/cifar100-10t-cil/er/sgd1e-4/shared/probe}\,{\scriptsize$\pm$\pn{e13/cifar100-10t-cil/er/sgd1e-4/shared/probesd}} & \pn{e13/cifar100-10t-cil/er/sgd1e-4/shared/norm} \\
ER & Adam, no decay & \pn{e13/cifar100-10t-cil/er/adam0/shared/acc}\,{\scriptsize$\pm$\pn{e13/cifar100-10t-cil/er/adam0/shared/accsd}} & \pn{e13/cifar100-10t-cil/er/adam0/shared_reinit/acc}\,{\scriptsize$\pm$\pn{e13/cifar100-10t-cil/er/adam0/shared_reinit/accsd}} & \pn{e13/cifar100-10t-cil/er/adam0/shared/probe}\,{\scriptsize$\pm$\pn{e13/cifar100-10t-cil/er/adam0/shared/probesd}} & \pn{e13/cifar100-10t-cil/er/adam0/shared/norm} \\
ER & Adam + L2 $10^{-4}$ & \pn{e13/cifar100-10t-cil/er/adaml21e-4/shared/acc}\,{\scriptsize$\pm$\pn{e13/cifar100-10t-cil/er/adaml21e-4/shared/accsd}} & \pn{e13/cifar100-10t-cil/er/adaml21e-4/shared_reinit/acc}\,{\scriptsize$\pm$\pn{e13/cifar100-10t-cil/er/adaml21e-4/shared_reinit/accsd}} & \pn{e13/cifar100-10t-cil/er/adaml21e-4/shared/probe}\,{\scriptsize$\pm$\pn{e13/cifar100-10t-cil/er/adaml21e-4/shared/probesd}} & \pn{e13/cifar100-10t-cil/er/adaml21e-4/shared/norm} \\
ER & Adam + L2 $5{\times}10^{-4}$ & \pn{e13/cifar100-10t-cil/er/adaml25e-4/shared/acc}\,{\scriptsize$\pm$\pn{e13/cifar100-10t-cil/er/adaml25e-4/shared/accsd}} & \pn{e13/cifar100-10t-cil/er/adaml25e-4/shared_reinit/acc}\,{\scriptsize$\pm$\pn{e13/cifar100-10t-cil/er/adaml25e-4/shared_reinit/accsd}} & \pn{e13/cifar100-10t-cil/er/adaml25e-4/shared/probe}\,{\scriptsize$\pm$\pn{e13/cifar100-10t-cil/er/adaml25e-4/shared/probesd}} & \pn{e13/cifar100-10t-cil/er/adaml25e-4/shared/norm} \\
ER & AdamW 0.05 & \pn{e13/cifar100-10t-cil/er/adamw0.05/shared/acc}\,{\scriptsize$\pm$\pn{e13/cifar100-10t-cil/er/adamw0.05/shared/accsd}} & \pn{e13/cifar100-10t-cil/er/adamw0.05/shared_reinit/acc}\,{\scriptsize$\pm$\pn{e13/cifar100-10t-cil/er/adamw0.05/shared_reinit/accsd}} & \pn{e13/cifar100-10t-cil/er/adamw0.05/shared/probe}\,{\scriptsize$\pm$\pn{e13/cifar100-10t-cil/er/adamw0.05/shared/probesd}} & \pn{e13/cifar100-10t-cil/er/adamw0.05/shared/norm} \\
\midrule
DER & SGD, $\lambda{=}10^{-4}$ & \pn{e13/cifar100-10t-cil/der/sgd1e-4/shared/acc}\,{\scriptsize$\pm$\pn{e13/cifar100-10t-cil/der/sgd1e-4/shared/accsd}} & \pn{e13/cifar100-10t-cil/der/sgd1e-4/shared_reinit/acc}\,{\scriptsize$\pm$\pn{e13/cifar100-10t-cil/der/sgd1e-4/shared_reinit/accsd}} & \pn{e13/cifar100-10t-cil/der/sgd1e-4/shared/probe}\,{\scriptsize$\pm$\pn{e13/cifar100-10t-cil/der/sgd1e-4/shared/probesd}} & \pn{e13/cifar100-10t-cil/der/sgd1e-4/shared/norm} \\
DER & Adam, no decay & \pn{e13/cifar100-10t-cil/der/adam0/shared/acc}\,{\scriptsize$\pm$\pn{e13/cifar100-10t-cil/der/adam0/shared/accsd}} & \pn{e13/cifar100-10t-cil/der/adam0/shared_reinit/acc}\,{\scriptsize$\pm$\pn{e13/cifar100-10t-cil/der/adam0/shared_reinit/accsd}} & \pn{e13/cifar100-10t-cil/der/adam0/shared/probe}\,{\scriptsize$\pm$\pn{e13/cifar100-10t-cil/der/adam0/shared/probesd}} & \pn{e13/cifar100-10t-cil/der/adam0/shared/norm} \\
DER & Adam + L2 $10^{-4}$ & \pn{e13/cifar100-10t-cil/der/adaml21e-4/shared/acc}\,{\scriptsize$\pm$\pn{e13/cifar100-10t-cil/der/adaml21e-4/shared/accsd}} & \pn{e13/cifar100-10t-cil/der/adaml21e-4/shared_reinit/acc}\,{\scriptsize$\pm$\pn{e13/cifar100-10t-cil/der/adaml21e-4/shared_reinit/accsd}} & \pn{e13/cifar100-10t-cil/der/adaml21e-4/shared/probe}\,{\scriptsize$\pm$\pn{e13/cifar100-10t-cil/der/adaml21e-4/shared/probesd}} & \pn{e13/cifar100-10t-cil/der/adaml21e-4/shared/norm} \\
DER & Adam + L2 $5{\times}10^{-4}$ & \pn{e13/cifar100-10t-cil/der/adaml25e-4/shared/acc}\,{\scriptsize$\pm$\pn{e13/cifar100-10t-cil/der/adaml25e-4/shared/accsd}} & \pn{e13/cifar100-10t-cil/der/adaml25e-4/shared_reinit/acc}\,{\scriptsize$\pm$\pn{e13/cifar100-10t-cil/der/adaml25e-4/shared_reinit/accsd}} & \pn{e13/cifar100-10t-cil/der/adaml25e-4/shared/probe}\,{\scriptsize$\pm$\pn{e13/cifar100-10t-cil/der/adaml25e-4/shared/probesd}} & \pn{e13/cifar100-10t-cil/der/adaml25e-4/shared/norm} \\
DER & AdamW 0.05 & \pn{e13/cifar100-10t-cil/der/adamw0.05/shared/acc}\,{\scriptsize$\pm$\pn{e13/cifar100-10t-cil/der/adamw0.05/shared/accsd}} & \pn{e13/cifar100-10t-cil/der/adamw0.05/shared_reinit/acc}\,{\scriptsize$\pm$\pn{e13/cifar100-10t-cil/der/adamw0.05/shared_reinit/accsd}} & \pn{e13/cifar100-10t-cil/der/adamw0.05/shared/probe}\,{\scriptsize$\pm$\pn{e13/cifar100-10t-cil/der/adamw0.05/shared/probesd}} & \pn{e13/cifar100-10t-cil/der/adamw0.05/shared/norm} \\
\bottomrule
\end{tabular}

\end{table}

In class-incremental learning the loss covers every class seen so far, so past rows receive real gradients and
old-head erasure cannot occur (old-row norm ratios in Table~\ref{tab:cil} are near or above one). Coupled decay
still costs ER \pn{e13d/cifar100-10t-cil/er/shared/adaml21e-4-vs-adamw0.05/acc/diff} points at $\lambda=10^{-4}$
(CI \pn{e13d/cifar100-10t-cil/er/shared/adaml21e-4-vs-adamw0.05/acc/ci}) and
\pn{e13d/cifar100-10t-cil/er/shared/adaml25e-4-vs-adamw0.05/acc/diff} at $5\times10^{-4}$, more than in the
task-incremental setting, while the per-task probe moves by only
\pn{e13d/cifar100-10t-cil/er/shared/adaml21e-4-vs-adamw0.05/probe/diff} and
\pn{e13d/cifar100-10t-cil/er/shared/adaml25e-4-vs-adamw0.05/probe/diff}. The loss is in telling tasks apart, and it
shows as a bias toward the newest task: under coupled decay \pn{e13/cifar100-10t-cil/er/adaml21e-4/shared/cilrec}\%
of test predictions fall in the last task's classes, against \pn{e13/cifar100-10t-cil/er/adamw0.05/shared/cilrec}\%
with AdamW (\pn{e13/cifar100-10t-cil/er/adaml25e-4/shared/cilrec}\% at $5\times10^{-4}$; 10\% if unbiased).

This is not the familiar recency bias from oversized new rows \citep{wu2019bic}: the newest rows are
\emph{smaller} than the old ones under every optimiser (norm ratio
\pn{e13/cifar100-10t-cil/er/adaml21e-4/shared/cilnormratio} with coupled decay,
\pn{e13/cifar100-10t-cil/er/adamw0.05/shared/cilnormratio} with AdamW), and removing all norm and bias differences
from the final classifier leaves the gap unchanged
(\pn{e13d/cifar100-10t-cil/er/shared/adaml21e-4-vs-adamw0.05/cilunit/diff} points with unit-norm rows; weight
aligning \citep{zhao2020wa} gives \pn{e13d/cifar100-10t-cil/er/shared/adaml21e-4-vs-adamw0.05/cilwa/diff};
Supplementary Table~\sref{tab:cilbias}). A larger cause is pre-erasure: rows of classes not yet seen get zero gradients and
are decayed before their task starts, as in Section~\ref{sec:future}. Re-initialising them when their task starts
raises coupled-decay accuracy by \pn{e13h/cifar100-10t-cil/er/adaml21e-4/shared_reinit-vs-shared/acc/diff} points
at $\lambda=10^{-4}$, lowers the newest-task share to \pn{e13/cifar100-10t-cil/er/adaml21e-4/shared_reinit/cilrec}\%,
and leaves a gap to AdamW of \pn{e13d/cifar100-10t-cil/er/shared_reinit/adaml21e-4-vs-adamw0.05/acc/diff} points
(CI \pn{e13d/cifar100-10t-cil/er/shared_reinit/adaml21e-4-vs-adamw0.05/acc/ci}); it does nothing for AdamW or Adam
without decay. At $5\times10^{-4}$ it recovers \pn{e13h/cifar100-10t-cil/er/adaml25e-4/shared_reinit-vs-shared/acc/diff}
points of a much larger gap, so at that strength most of the cost lies elsewhere. (Our DER implementation fails in
this setting under every optimiser, so we report ER only.)

\subsection{EWC: the cost depends on its strength}
\label{sec:ewc}

Table~\ref{tab:benchmark} uses one EWC strength, 100, for every optimiser. Re-tuning it for each Adam variant on held-out data
(Supplementary Table~\sref{tab:ewc}) selects $\lambda_{\rm EWC}=\pn{e13ewc/adaml21e-4/chosen}$ for all three, and
there the coupled cost disappears (\pn{e13ewc/adaml21e-4-vs-adamw0.05/diff} points, CI
\pn{e13ewc/adaml21e-4-vs-adamw0.05/ci}): a strong quadratic penalty gives the old head rows a gradient of their own
and leaves the decay little to act on. The EWC row of Table~\ref{tab:benchmark} therefore describes one common
setting, not a cost EWC always pays; ER and LwF have no comparable strength parameter.

\section{Pretrained transformers}
\label{sec:vit}

\begin{table}[t]
\centering
\caption{Pretrained ViT-S/16 on 10-task Split CIFAR-100, shared head sliced per task: final accuracy (\%,
task-incremental unless stated; mean $\pm$ s.d.\ over $n$ seeds) and the paired difference between coupled decay
and AdamW (points, 95\% CI). \emph{Frozen backbone}: only the linear head is trained, on fixed features.
\emph{State kept}: one optimiser for the run.}
\label{tab:vit}
\scriptsize\setlength{\tabcolsep}{3pt}
\begin{tabular}{llccccc}
\toprule
Backbone & Method & Adam, no decay & Adam + L2 $10^{-4}$ & AdamW 0.05 & L2 $-$ AdamW [95\% CI] & n \\
\midrule
Full fine-tuning & Fine-tune & \pn{e14/finetune-cifar100-10t/uniform/adam0/shared/acc}\,{\scriptsize$\pm$\pn{e14/finetune-cifar100-10t/uniform/adam0/shared/accsd}} & \pn{e14/finetune-cifar100-10t/uniform/adaml21e-4/shared/acc}\,{\scriptsize$\pm$\pn{e14/finetune-cifar100-10t/uniform/adaml21e-4/shared/accsd}} & \pn{e14/finetune-cifar100-10t/uniform/adamw0.05/shared/acc}\,{\scriptsize$\pm$\pn{e14/finetune-cifar100-10t/uniform/adamw0.05/shared/accsd}} & \pn{e14d/finetune-cifar100-10t/uniform/shared/adaml21e-4-vs-adamw0.05/acc/diff} \pn{e14d/finetune-cifar100-10t/uniform/shared/adaml21e-4-vs-adamw0.05/acc/ci} & 5 \\
 & ER & \pn{e14/finetune-cifar100-10t/er/adam0/shared/acc}\,{\scriptsize$\pm$\pn{e14/finetune-cifar100-10t/er/adam0/shared/accsd}} & \pn{e14/finetune-cifar100-10t/er/adaml21e-4/shared/acc}\,{\scriptsize$\pm$\pn{e14/finetune-cifar100-10t/er/adaml21e-4/shared/accsd}} & \pn{e14/finetune-cifar100-10t/er/adamw0.05/shared/acc}\,{\scriptsize$\pm$\pn{e14/finetune-cifar100-10t/er/adamw0.05/shared/accsd}} & \pn{e14d/finetune-cifar100-10t/er/shared/adaml21e-4-vs-adamw0.05/acc/diff} \pn{e14d/finetune-cifar100-10t/er/shared/adaml21e-4-vs-adamw0.05/acc/ci} & 5 \\
 & ER, class-IL & \pn{e14/finetune-cifar100-10t-cil/er/adam0/shared/acc}\,{\scriptsize$\pm$\pn{e14/finetune-cifar100-10t-cil/er/adam0/shared/accsd}} & \pn{e14/finetune-cifar100-10t-cil/er/adaml21e-4/shared/acc}\,{\scriptsize$\pm$\pn{e14/finetune-cifar100-10t-cil/er/adaml21e-4/shared/accsd}} & \pn{e14/finetune-cifar100-10t-cil/er/adamw0.05/shared/acc}\,{\scriptsize$\pm$\pn{e14/finetune-cifar100-10t-cil/er/adamw0.05/shared/accsd}} & \pn{e14d/finetune-cifar100-10t-cil/er/shared/adaml21e-4-vs-adamw0.05/acc/diff} \pn{e14d/finetune-cifar100-10t-cil/er/shared/adaml21e-4-vs-adamw0.05/acc/ci} & 3 \\
 & Fine-tune, state kept & \pn{e14/finetune-cifar100-10t-keep/uniform/adam0/shared/acc}\,{\scriptsize$\pm$\pn{e14/finetune-cifar100-10t-keep/uniform/adam0/shared/accsd}} & \pn{e14/finetune-cifar100-10t-keep/uniform/adaml21e-4/shared/acc}\,{\scriptsize$\pm$\pn{e14/finetune-cifar100-10t-keep/uniform/adaml21e-4/shared/accsd}} & \pn{e14/finetune-cifar100-10t-keep/uniform/adamw0.05/shared/acc}\,{\scriptsize$\pm$\pn{e14/finetune-cifar100-10t-keep/uniform/adamw0.05/shared/accsd}} & \pn{e14d/finetune-cifar100-10t-keep/uniform/shared/adaml21e-4-vs-adamw0.05/acc/diff} \pn{e14d/finetune-cifar100-10t-keep/uniform/shared/adaml21e-4-vs-adamw0.05/acc/ci} & 3 \\
 & ER, state kept & \pn{e14/finetune-cifar100-10t-keep/er/adam0/shared/acc}\,{\scriptsize$\pm$\pn{e14/finetune-cifar100-10t-keep/er/adam0/shared/accsd}} & \pn{e14/finetune-cifar100-10t-keep/er/adaml21e-4/shared/acc}\,{\scriptsize$\pm$\pn{e14/finetune-cifar100-10t-keep/er/adaml21e-4/shared/accsd}} & \pn{e14/finetune-cifar100-10t-keep/er/adamw0.05/shared/acc}\,{\scriptsize$\pm$\pn{e14/finetune-cifar100-10t-keep/er/adamw0.05/shared/accsd}} & \pn{e14d/finetune-cifar100-10t-keep/er/shared/adaml21e-4-vs-adamw0.05/acc/diff} \pn{e14d/finetune-cifar100-10t-keep/er/shared/adaml21e-4-vs-adamw0.05/acc/ci} & 3 \\
\midrule
Frozen backbone & Fine-tune (head only) & \pn{e14/frozen-cifar100-10t/uniform/adam0/shared/acc}\,{\scriptsize$\pm$\pn{e14/frozen-cifar100-10t/uniform/adam0/shared/accsd}} & \pn{e14/frozen-cifar100-10t/uniform/adaml21e-4/shared/acc}\,{\scriptsize$\pm$\pn{e14/frozen-cifar100-10t/uniform/adaml21e-4/shared/accsd}} & \pn{e14/frozen-cifar100-10t/uniform/adamw0.05/shared/acc}\,{\scriptsize$\pm$\pn{e14/frozen-cifar100-10t/uniform/adamw0.05/shared/accsd}} & \pn{e14d/frozen-cifar100-10t/uniform/shared/adaml21e-4-vs-adamw0.05/acc/diff} \pn{e14d/frozen-cifar100-10t/uniform/shared/adaml21e-4-vs-adamw0.05/acc/ci} & 10 \\
 & ER (head only) & \pn{e14/frozen-cifar100-10t/er/adam0/shared/acc}\,{\scriptsize$\pm$\pn{e14/frozen-cifar100-10t/er/adam0/shared/accsd}} & \pn{e14/frozen-cifar100-10t/er/adaml21e-4/shared/acc}\,{\scriptsize$\pm$\pn{e14/frozen-cifar100-10t/er/adaml21e-4/shared/accsd}} & \pn{e14/frozen-cifar100-10t/er/adamw0.05/shared/acc}\,{\scriptsize$\pm$\pn{e14/frozen-cifar100-10t/er/adamw0.05/shared/accsd}} & \pn{e14d/frozen-cifar100-10t/er/shared/adaml21e-4-vs-adamw0.05/acc/diff} \pn{e14d/frozen-cifar100-10t/er/shared/adaml21e-4-vs-adamw0.05/acc/ci} & 10 \\
 & Fine-tune, state kept & \pn{e14/frozen-cifar100-10t-keep/uniform/adam0/shared/acc}\,{\scriptsize$\pm$\pn{e14/frozen-cifar100-10t-keep/uniform/adam0/shared/accsd}} & \pn{e14/frozen-cifar100-10t-keep/uniform/adaml21e-4/shared/acc}\,{\scriptsize$\pm$\pn{e14/frozen-cifar100-10t-keep/uniform/adaml21e-4/shared/accsd}} & \pn{e14/frozen-cifar100-10t-keep/uniform/adamw0.05/shared/acc}\,{\scriptsize$\pm$\pn{e14/frozen-cifar100-10t-keep/uniform/adamw0.05/shared/accsd}} & \pn{e14d/frozen-cifar100-10t-keep/uniform/shared/adaml21e-4-vs-adamw0.05/acc/diff} \pn{e14d/frozen-cifar100-10t-keep/uniform/shared/adaml21e-4-vs-adamw0.05/acc/ci} & 10 \\
\bottomrule
\end{tabular}

\end{table}

Continual learning increasingly starts from a pretrained backbone, so we repeat the main comparison with an
ImageNet-pretrained ViT-S/16 (Table~\ref{tab:vit}). Pretraining does not remove the cost. With full
fine-tuning and no protection, coupled decay at $\lambda=10^{-4}$ lowers task-incremental accuracy from
\pn{e14/finetune-cifar100-10t/uniform/adamw0.05/shared/acc}\% (AdamW) to
\pn{e14/finetune-cifar100-10t/uniform/adaml21e-4/shared/acc}\%
(\pn{e14d/finetune-cifar100-10t/uniform/shared/adaml21e-4-vs-adamw0.05/acc/diff} points, CI
\pn{e14d/finetune-cifar100-10t/uniform/shared/adaml21e-4-vs-adamw0.05/acc/ci}), while AdamW and Adam without decay
are indistinguishable. With replay the cost is
\pn{e14d/finetune-cifar100-10t/er/shared/adaml21e-4-vs-adamw0.05/acc/diff} points
(CI \pn{e14d/finetune-cifar100-10t/er/shared/adaml21e-4-vs-adamw0.05/acc/ci}), and in class-incremental ER
\pn{e14d/finetune-cifar100-10t-cil/er/shared/adaml21e-4-vs-adamw0.05/acc/diff}. Both gaps survive choosing each
optimiser's learning rate on held-out data from $\{3\times10^{-5},10^{-4},3\times10^{-4}\}$:
\pn{e14lr/uniform/adaml21e-4-vs-adamw0.05/best/diff} points without protection (CI
\pn{e14lr/uniform/adaml21e-4-vs-adamw0.05/best/ci}) and
\pn{e14lr/er/adaml21e-4-vs-adamw0.05/best/diff} with replay (CI \pn{e14lr/er/adaml21e-4-vs-adamw0.05/best/ci}),
with \pn{e14lr/er/adaml21e-4/nsel} seeds per learning rate.

The decomposition of Eq.~\eqref{eq:decomp} locates the large loss without protection. Restoring each old task's
rows recovers \pn{e14/finetune-cifar100-10t/uniform/adaml21e-4/shared/erasure} points of its accuracy under coupled
decay (CI \pn{e14/finetune-cifar100-10t/uniform/adaml21e-4/shared/erasurepair/ci}) and nothing under AdamW, while a
probe refit on the final features differs from AdamW by only
\pn{e14d/finetune-cifar100-10t/uniform/shared/adaml21e-4-vs-adamw0.05/probe/diff} points: the pretrained features
keep most of the old tasks, and the head loses them. Most of the remainder is misfit between the surviving rows and
the features
(\pn{e14/finetune-cifar100-10t/uniform/adaml21e-4/shared/misfit} points, against
\pn{e14/finetune-cifar100-10t/uniform/adamw0.05/shared/misfit} under AdamW). Future rows are pre-erased as
in Section~\ref{sec:future}: under coupled decay a task's rows start its task at
\pn{e14/finetune-cifar100-10t/uniform/adaml21e-4/shared/startnorm} of their initial norm, against
\pn{e14/finetune-cifar100-10t/uniform/adamw0.05/shared/startnorm} under AdamW.

\paragraph{A frozen backbone isolates the head} Freezing the backbone removes every route except the head, which is
also how many methods built on pretrained models are trained. Here the old rows receive exactly zero gradients
after their task, and the result is unambiguous. With Adam without decay, AdamW or SGD, nothing changes after a task
ends: restored and end-of-run accuracy are identical, and final accuracy is
\pn{e14/frozen-cifar100-10t/uniform/adam0/shared/acc}\%. With coupled decay it is
\pn{e14/frozen-cifar100-10t/uniform/adaml21e-4/shared/acc}\%
(\pn{e14d/frozen-cifar100-10t/uniform/shared/adaml21e-4-vs-adamw0.05/acc/diff} points against AdamW, CI
\pn{e14d/frozen-cifar100-10t/uniform/shared/adaml21e-4-vs-adamw0.05/acc/ci}, ten seeds), old-head norm
\pn{e14/frozen-cifar100-10t/uniform/adaml21e-4/shared/norm}, and restoring the rows recovers
\pn{e14/frozen-cifar100-10t/uniform/adaml21e-4/shared/erasure} points. The loss does not shrink with $\lambda$
(Supplementary Table~\sref{tab:vitsweep}): final accuracy is
\pn{e14/frozen-cifar100-10t/uniform/adaml21e-5/shared/acc}\%, \pn{e14/frozen-cifar100-10t/uniform/adaml21e-4/shared/acc}\%
and \pn{e14/frozen-cifar100-10t/uniform/adaml21e-3/shared/acc}\% at $\lambda=10^{-5}$, $10^{-4}$ and $10^{-3}$,
as Proposition~\ref{prop:silent}(b) predicts for zero gradients and fresh optimiser state, while AdamW from 0.01 to
0.1 leaves accuracy unchanged.

Three conditions remove the effect, and each matches the mechanism. With replay, the old rows receive gradients
from the buffer, and coupled decay costs \pn{e14d/frozen-cifar100-10t/er/shared/adaml21e-4-vs-adamw0.05/acc/diff}
points. In class-incremental training every seen row is in the loss; without replay, class-incremental accuracy is near chance under
every optimiser (\pn{e14/frozen-cifar100-10t-cil/uniform/adaml21e-4/shared/cil}\% with coupled decay,
\pn{e14/frozen-cifar100-10t-cil/uniform/adamw0.05/shared/cil}\% with AdamW), and with replay coupled decay is no worse than AdamW
(\pn{e14d/frozen-cifar100-10t-cil/er/shared/adaml21e-4-vs-adamw0.05/acc/diff}). With one optimiser for the run, the
cost is \pn{e14d/frozen-cifar100-10t-keep/uniform/shared/adaml21e-4-vs-adamw0.05/acc/diff} points: the whole run
lasts about 3{,}500 steps, old rows keep
\pn{e14/frozen-cifar100-10t-keep/uniform/adaml21e-4/shared/norm} of their norm, and while Adam's second moment still holds an old row's gradients the row decays far more
slowly (Section~\ref{sec:state}). The same holds with full fine-tuning: keeping the state
leaves coupled decay \pn{e14d/finetune-cifar100-10t-keep/uniform/shared/adaml21e-4-vs-adamw0.05/acc/diff} points
(CI \pn{e14d/finetune-cifar100-10t-keep/uniform/shared/adaml21e-4-vs-adamw0.05/acc/ci}) and
\pn{e14d/finetune-cifar100-10t-keep/er/shared/adaml21e-4-vs-adamw0.05/acc/diff}
(CI \pn{e14d/finetune-cifar100-10t-keep/er/shared/adaml21e-4-vs-adamw0.05/acc/ci}) below AdamW, intervals that
include zero with three seeds, and raises coupled fine-tuning without protection by
\pn{e14k/uniform/adaml21e-4/keep-vs-reset/diff} points.

\section{Mechanism 1: head erasure}
\label{sec:head}

\begin{table}[t]
\centering
\caption{Head erasure in the two-phase protocol (E10): Phase-1 accuracy after Phase 2 with the end-of-run head,
with the old head rows restored to their end-of-Phase-1 values, and with a refit linear probe (\%, mean $\pm$ s.d.\
over \pn{e10/resnet18c10050/sgd/n} seeds); old-head norm = norm at the end / norm at the end of Phase 1. \emph{separate, \texttt{None}} and
\emph{separate, zeros}: separate heads cleared with \texttt{zero\_grad(set\_to\_none=True/False)}. Chance level in
brackets. All configurations are in Supplementary Table~\sref{tab:e10all}.}
\label{tab:e10}
\scriptsize\setlength{\tabcolsep}{3pt}
\begin{tabular}{lllcccc}
\toprule
Model (chance) & Phase-2 optimizer & Head & old-head norm & end head & restored head & probe \\
\midrule
HybridNet (20.0) & Adam + L2 $10^{-4}$ & separate, \texttt{None} & \pn{e10/hybridhh/adaml2/adaml2-wd0.0001-separatenone/norm} & \pn{e10/hybridhh/adaml2/adaml2-wd0.0001-separatenone/end}\,{\scriptsize$\pm$\pn{e10/hybridhh/adaml2/adaml2-wd0.0001-separatenone/endsd}} & \pn{e10/hybridhh/adaml2/adaml2-wd0.0001-separatenone/restored}\,{\scriptsize$\pm$\pn{e10/hybridhh/adaml2/adaml2-wd0.0001-separatenone/restoredsd}} & \pn{e10/hybridhh/adaml2/adaml2-wd0.0001-separatenone/probe}\,{\scriptsize$\pm$\pn{e10/hybridhh/adaml2/adaml2-wd0.0001-separatenone/probesd}} \\
 & Adam + L2 $10^{-4}$ & separate, zeros & \pn{e10/hybridhh/adaml2/adaml2-wd0.0001-separatezeros/norm} & \pn{e10/hybridhh/adaml2/adaml2-wd0.0001-separatezeros/end}\,{\scriptsize$\pm$\pn{e10/hybridhh/adaml2/adaml2-wd0.0001-separatezeros/endsd}} & \pn{e10/hybridhh/adaml2/adaml2-wd0.0001-separatezeros/restored}\,{\scriptsize$\pm$\pn{e10/hybridhh/adaml2/adaml2-wd0.0001-separatezeros/restoredsd}} & \pn{e10/hybridhh/adaml2/adaml2-wd0.0001-separatezeros/probe}\,{\scriptsize$\pm$\pn{e10/hybridhh/adaml2/adaml2-wd0.0001-separatezeros/probesd}} \\
 & Adam + L2 $10^{-4}$ & shared & \pn{e10/hybridhh/adaml2/adaml2-wd0.0001-shared/norm} & \pn{e10/hybridhh/adaml2/adaml2-wd0.0001-shared/end}\,{\scriptsize$\pm$\pn{e10/hybridhh/adaml2/adaml2-wd0.0001-shared/endsd}} & \pn{e10/hybridhh/adaml2/adaml2-wd0.0001-shared/restored}\,{\scriptsize$\pm$\pn{e10/hybridhh/adaml2/adaml2-wd0.0001-shared/restoredsd}} & \pn{e10/hybridhh/adaml2/adaml2-wd0.0001-shared/probe}\,{\scriptsize$\pm$\pn{e10/hybridhh/adaml2/adaml2-wd0.0001-shared/probesd}} \\
 & AdamW $5{\times}10^{-4}$ & shared & \pn{e10/hybridhh/adaml2/adamw-wd0.0005-shared/norm} & \pn{e10/hybridhh/adaml2/adamw-wd0.0005-shared/end}\,{\scriptsize$\pm$\pn{e10/hybridhh/adaml2/adamw-wd0.0005-shared/endsd}} & \pn{e10/hybridhh/adaml2/adamw-wd0.0005-shared/restored}\,{\scriptsize$\pm$\pn{e10/hybridhh/adaml2/adamw-wd0.0005-shared/restoredsd}} & \pn{e10/hybridhh/adaml2/adamw-wd0.0005-shared/probe}\,{\scriptsize$\pm$\pn{e10/hybridhh/adaml2/adamw-wd0.0005-shared/probesd}} \\
 & SGD $5{\times}10^{-4}$ & shared & \pn{e10/hybridhh/adaml2/sgd-wd0.0005-shared/norm} & \pn{e10/hybridhh/adaml2/sgd-wd0.0005-shared/end}\,{\scriptsize$\pm$\pn{e10/hybridhh/adaml2/sgd-wd0.0005-shared/endsd}} & \pn{e10/hybridhh/adaml2/sgd-wd0.0005-shared/restored}\,{\scriptsize$\pm$\pn{e10/hybridhh/adaml2/sgd-wd0.0005-shared/restoredsd}} & \pn{e10/hybridhh/adaml2/sgd-wd0.0005-shared/probe}\,{\scriptsize$\pm$\pn{e10/hybridhh/adaml2/sgd-wd0.0005-shared/probesd}} \\
\midrule
LayeredNet (16.7) & Adam + L2 $10^{-4}$ & separate, \texttt{None} & \pn{e10/layeredav/adaml2/adaml2-wd0.0001-separatenone/norm} & \pn{e10/layeredav/adaml2/adaml2-wd0.0001-separatenone/end}\,{\scriptsize$\pm$\pn{e10/layeredav/adaml2/adaml2-wd0.0001-separatenone/endsd}} & \pn{e10/layeredav/adaml2/adaml2-wd0.0001-separatenone/restored}\,{\scriptsize$\pm$\pn{e10/layeredav/adaml2/adaml2-wd0.0001-separatenone/restoredsd}} & \pn{e10/layeredav/adaml2/adaml2-wd0.0001-separatenone/probe}\,{\scriptsize$\pm$\pn{e10/layeredav/adaml2/adaml2-wd0.0001-separatenone/probesd}} \\
 & Adam + L2 $10^{-4}$ & separate, zeros & \pn{e10/layeredav/adaml2/adaml2-wd0.0001-separatezeros/norm} & \pn{e10/layeredav/adaml2/adaml2-wd0.0001-separatezeros/end}\,{\scriptsize$\pm$\pn{e10/layeredav/adaml2/adaml2-wd0.0001-separatezeros/endsd}} & \pn{e10/layeredav/adaml2/adaml2-wd0.0001-separatezeros/restored}\,{\scriptsize$\pm$\pn{e10/layeredav/adaml2/adaml2-wd0.0001-separatezeros/restoredsd}} & \pn{e10/layeredav/adaml2/adaml2-wd0.0001-separatezeros/probe}\,{\scriptsize$\pm$\pn{e10/layeredav/adaml2/adaml2-wd0.0001-separatezeros/probesd}} \\
 & Adam + L2 $10^{-4}$ & shared & \pn{e10/layeredav/adaml2/adaml2-wd0.0001-shared/norm} & \pn{e10/layeredav/adaml2/adaml2-wd0.0001-shared/end}\,{\scriptsize$\pm$\pn{e10/layeredav/adaml2/adaml2-wd0.0001-shared/endsd}} & \pn{e10/layeredav/adaml2/adaml2-wd0.0001-shared/restored}\,{\scriptsize$\pm$\pn{e10/layeredav/adaml2/adaml2-wd0.0001-shared/restoredsd}} & \pn{e10/layeredav/adaml2/adaml2-wd0.0001-shared/probe}\,{\scriptsize$\pm$\pn{e10/layeredav/adaml2/adaml2-wd0.0001-shared/probesd}} \\
 & AdamW $5{\times}10^{-4}$ & shared & \pn{e10/layeredav/adaml2/adamw-wd0.0005-shared/norm} & \pn{e10/layeredav/adaml2/adamw-wd0.0005-shared/end}\,{\scriptsize$\pm$\pn{e10/layeredav/adaml2/adamw-wd0.0005-shared/endsd}} & \pn{e10/layeredav/adaml2/adamw-wd0.0005-shared/restored}\,{\scriptsize$\pm$\pn{e10/layeredav/adaml2/adamw-wd0.0005-shared/restoredsd}} & \pn{e10/layeredav/adaml2/adamw-wd0.0005-shared/probe}\,{\scriptsize$\pm$\pn{e10/layeredav/adaml2/adamw-wd0.0005-shared/probesd}} \\
 & SGD $5{\times}10^{-4}$ & shared & \pn{e10/layeredav/adaml2/sgd-wd0.0005-shared/norm} & \pn{e10/layeredav/adaml2/sgd-wd0.0005-shared/end}\,{\scriptsize$\pm$\pn{e10/layeredav/adaml2/sgd-wd0.0005-shared/endsd}} & \pn{e10/layeredav/adaml2/sgd-wd0.0005-shared/restored}\,{\scriptsize$\pm$\pn{e10/layeredav/adaml2/sgd-wd0.0005-shared/restoredsd}} & \pn{e10/layeredav/adaml2/sgd-wd0.0005-shared/probe}\,{\scriptsize$\pm$\pn{e10/layeredav/adaml2/sgd-wd0.0005-shared/probesd}} \\
\midrule
ResNet-18 (2.0) & Adam + L2 $10^{-4}$ & separate, \texttt{None} & \pn{e10/resnet18c10050/sgd/adaml2-wd0.0001-separatenone/norm} & \pn{e10/resnet18c10050/sgd/adaml2-wd0.0001-separatenone/end}\,{\scriptsize$\pm$\pn{e10/resnet18c10050/sgd/adaml2-wd0.0001-separatenone/endsd}} & \pn{e10/resnet18c10050/sgd/adaml2-wd0.0001-separatenone/restored}\,{\scriptsize$\pm$\pn{e10/resnet18c10050/sgd/adaml2-wd0.0001-separatenone/restoredsd}} & \pn{e10/resnet18c10050/sgd/adaml2-wd0.0001-separatenone/probe}\,{\scriptsize$\pm$\pn{e10/resnet18c10050/sgd/adaml2-wd0.0001-separatenone/probesd}} \\
 & Adam + L2 $10^{-4}$ & separate, zeros & \pn{e10/resnet18c10050/sgd/adaml2-wd0.0001-separatezeros/norm} & \pn{e10/resnet18c10050/sgd/adaml2-wd0.0001-separatezeros/end}\,{\scriptsize$\pm$\pn{e10/resnet18c10050/sgd/adaml2-wd0.0001-separatezeros/endsd}} & \pn{e10/resnet18c10050/sgd/adaml2-wd0.0001-separatezeros/restored}\,{\scriptsize$\pm$\pn{e10/resnet18c10050/sgd/adaml2-wd0.0001-separatezeros/restoredsd}} & \pn{e10/resnet18c10050/sgd/adaml2-wd0.0001-separatezeros/probe}\,{\scriptsize$\pm$\pn{e10/resnet18c10050/sgd/adaml2-wd0.0001-separatezeros/probesd}} \\
 & Adam + L2 $10^{-4}$ & shared & \pn{e10/resnet18c10050/sgd/adaml2-wd0.0001-shared/norm} & \pn{e10/resnet18c10050/sgd/adaml2-wd0.0001-shared/end}\,{\scriptsize$\pm$\pn{e10/resnet18c10050/sgd/adaml2-wd0.0001-shared/endsd}} & \pn{e10/resnet18c10050/sgd/adaml2-wd0.0001-shared/restored}\,{\scriptsize$\pm$\pn{e10/resnet18c10050/sgd/adaml2-wd0.0001-shared/restoredsd}} & \pn{e10/resnet18c10050/sgd/adaml2-wd0.0001-shared/probe}\,{\scriptsize$\pm$\pn{e10/resnet18c10050/sgd/adaml2-wd0.0001-shared/probesd}} \\
 & AdamW $5{\times}10^{-4}$ & shared & \pn{e10/resnet18c10050/sgd/adamw-wd0.0005-shared/norm} & \pn{e10/resnet18c10050/sgd/adamw-wd0.0005-shared/end}\,{\scriptsize$\pm$\pn{e10/resnet18c10050/sgd/adamw-wd0.0005-shared/endsd}} & \pn{e10/resnet18c10050/sgd/adamw-wd0.0005-shared/restored}\,{\scriptsize$\pm$\pn{e10/resnet18c10050/sgd/adamw-wd0.0005-shared/restoredsd}} & \pn{e10/resnet18c10050/sgd/adamw-wd0.0005-shared/probe}\,{\scriptsize$\pm$\pn{e10/resnet18c10050/sgd/adamw-wd0.0005-shared/probesd}} \\
 & SGD $5{\times}10^{-4}$ & shared & \pn{e10/resnet18c10050/sgd/sgd-wd0.0005-shared/norm} & \pn{e10/resnet18c10050/sgd/sgd-wd0.0005-shared/end}\,{\scriptsize$\pm$\pn{e10/resnet18c10050/sgd/sgd-wd0.0005-shared/endsd}} & \pn{e10/resnet18c10050/sgd/sgd-wd0.0005-shared/restored}\,{\scriptsize$\pm$\pn{e10/resnet18c10050/sgd/sgd-wd0.0005-shared/restoredsd}} & \pn{e10/resnet18c10050/sgd/sgd-wd0.0005-shared/probe}\,{\scriptsize$\pm$\pn{e10/resnet18c10050/sgd/sgd-wd0.0005-shared/probesd}} \\
\bottomrule
\end{tabular}

\end{table}

\paragraph{Trigger} Head erasure needs coupled decay normalised per element (Adam + L2) and old head rows
that hold a gradient \emph{tensor} rather than \texttt{None}. Table~\ref{tab:e10} crosses the head layout with the optimiser. With a shared, sliced head, or with separate heads
cleared by \texttt{set\_to\_none=False}, Adam + L2 drives the old-head norm ratio to 0.000 at both
$\lambda=10^{-4}$ and $5\times10^{-4}$. Phase-1 accuracy with the end-of-run head falls to or near chance:
\pn{e10/layeredav/adaml2/adaml2-wd0.0001-shared/end}\% for LayeredNet (chance \pn{e10/chance/layeredav}\%),
\pn{e10/resnet18c10050/sgd/adaml2-wd0.0001-shared/end}\% for ResNet-18 (chance \pn{e10/chance/resnet18c10050}\%)
and \pn{e10/hybridhh/adaml2/adaml2-wd0.0001-shared/end}\% for HybridNet (chance \pn{e10/chance/hybridhh}\%).
Restoring the old rows brings it back to \pn{e10/layeredav/adaml2/adaml2-wd0.0001-shared/restored}\%,
\pn{e10/resnet18c10050/sgd/adaml2-wd0.0001-shared/restored}\% and
\pn{e10/hybridhh/adaml2/adaml2-wd0.0001-shared/restored}\%, the values reached with protected separate heads
(paired gains \pn{e10p/layeredav/adaml2/adaml2-wd0.0001-shared/erasure/diff},
\pn{e10p/resnet18c10050/sgd/adaml2-wd0.0001-shared/erasure/diff} and
\pn{e10p/hybridhh/adaml2/adaml2-wd0.0001-shared/erasure/diff} points, positive in every seed; ResNet-18 CI
\pn{e10p/resnet18c10050/sgd/adaml2-wd0.0001-shared/erasure/ci}), and the linear probe shows that the features still
encode the old task. With separate heads and
\texttt{set\_to\_none=True} the old head is untouched (ratio 1.000). SGD with $\lambda=5\times10^{-4}$ shrinks the
head uniformly, which does not change the argmax, and AdamW leaves it essentially unchanged. For a shared head the
trigger does not depend on the PyTorch version; for separate heads it is the pre-2.0 default.

\paragraph{How much of measured forgetting it is} By Eq.~\eqref{eq:decomp}, in the
\pn{e10range/erasure/cells} configurations with erasure, it accounts for
\pn{e10range/erasure/erasure/min}--\pn{e10range/erasure/erasure/max}\% of the forgetting measured with the head;
without erasure, most measured forgetting is head/feature misfit
(\pn{e10range/noerasure/misfit/min}--\pn{e10range/noerasure/misfit/max}\%). Erasure adds to the other terms rather
than replacing them: restored-head and probe accuracies with a shared head equal those with protected separate
heads.

\subsection{Future heads are erased before their task begins}
\label{sec:future}

\begin{table}[t]
\centering
\caption{The pre-erasure control, 20-task Split CIFAR-100. \emph{shared, re-init}: each task's rows of the
shared head are re-initialised when the task starts. Final accuracy and linear probe, \%, 5 seeds (3 for
separate heads with ER).}
\label{tab:reinit}
\scriptsize\setlength{\tabcolsep}{3pt}
\begin{tabular}{llcccccc}
\toprule
 & & \multicolumn{3}{c}{Final accuracy} & \multicolumn{3}{c}{Linear probe} \\
\cmidrule(lr){3-5}\cmidrule(lr){6-8}
Method & Optimizer & shared & shared, re-init & separate & shared & shared, re-init & separate \\
\midrule
Fine-tune & Adam, no decay & \pn{e13/cifar100-20t/uniform/adam0/shared/acc}\,{\scriptsize$\pm$\pn{e13/cifar100-20t/uniform/adam0/shared/accsd}} & \pn{e13/cifar100-20t/uniform/adam0/shared_reinit/acc}\,{\scriptsize$\pm$\pn{e13/cifar100-20t/uniform/adam0/shared_reinit/accsd}} & \pn{e13/cifar100-20t/uniform/adam0/separate/acc}\,{\scriptsize$\pm$\pn{e13/cifar100-20t/uniform/adam0/separate/accsd}} & \pn{e13/cifar100-20t/uniform/adam0/shared/probe}\,{\scriptsize$\pm$\pn{e13/cifar100-20t/uniform/adam0/shared/probesd}} & \pn{e13/cifar100-20t/uniform/adam0/shared_reinit/probe}\,{\scriptsize$\pm$\pn{e13/cifar100-20t/uniform/adam0/shared_reinit/probesd}} & \pn{e13/cifar100-20t/uniform/adam0/separate/probe}\,{\scriptsize$\pm$\pn{e13/cifar100-20t/uniform/adam0/separate/probesd}} \\
Fine-tune & Adam + L2 $10^{-4}$ & \pn{e13/cifar100-20t/uniform/adaml21e-4/shared/acc}\,{\scriptsize$\pm$\pn{e13/cifar100-20t/uniform/adaml21e-4/shared/accsd}} & \pn{e13/cifar100-20t/uniform/adaml21e-4/shared_reinit/acc}\,{\scriptsize$\pm$\pn{e13/cifar100-20t/uniform/adaml21e-4/shared_reinit/accsd}} & \pn{e13/cifar100-20t/uniform/adaml21e-4/separate/acc}\,{\scriptsize$\pm$\pn{e13/cifar100-20t/uniform/adaml21e-4/separate/accsd}} & \pn{e13/cifar100-20t/uniform/adaml21e-4/shared/probe}\,{\scriptsize$\pm$\pn{e13/cifar100-20t/uniform/adaml21e-4/shared/probesd}} & \pn{e13/cifar100-20t/uniform/adaml21e-4/shared_reinit/probe}\,{\scriptsize$\pm$\pn{e13/cifar100-20t/uniform/adaml21e-4/shared_reinit/probesd}} & \pn{e13/cifar100-20t/uniform/adaml21e-4/separate/probe}\,{\scriptsize$\pm$\pn{e13/cifar100-20t/uniform/adaml21e-4/separate/probesd}} \\
Fine-tune & Adam + L2 $5{\times}10^{-4}$ & \pn{e13/cifar100-20t/uniform/adaml25e-4/shared/acc}\,{\scriptsize$\pm$\pn{e13/cifar100-20t/uniform/adaml25e-4/shared/accsd}} & \pn{e13/cifar100-20t/uniform/adaml25e-4/shared_reinit/acc}\,{\scriptsize$\pm$\pn{e13/cifar100-20t/uniform/adaml25e-4/shared_reinit/accsd}} & \pn{e13/cifar100-20t/uniform/adaml25e-4/separate/acc}\,{\scriptsize$\pm$\pn{e13/cifar100-20t/uniform/adaml25e-4/separate/accsd}} & \pn{e13/cifar100-20t/uniform/adaml25e-4/shared/probe}\,{\scriptsize$\pm$\pn{e13/cifar100-20t/uniform/adaml25e-4/shared/probesd}} & \pn{e13/cifar100-20t/uniform/adaml25e-4/shared_reinit/probe}\,{\scriptsize$\pm$\pn{e13/cifar100-20t/uniform/adaml25e-4/shared_reinit/probesd}} & \pn{e13/cifar100-20t/uniform/adaml25e-4/separate/probe}\,{\scriptsize$\pm$\pn{e13/cifar100-20t/uniform/adaml25e-4/separate/probesd}} \\
LwF & Adam, no decay & \pn{e13/cifar100-20t/lwf/adam0/shared/acc}\,{\scriptsize$\pm$\pn{e13/cifar100-20t/lwf/adam0/shared/accsd}} & \pn{e13/cifar100-20t/lwf/adam0/shared_reinit/acc}\,{\scriptsize$\pm$\pn{e13/cifar100-20t/lwf/adam0/shared_reinit/accsd}} & \pn{e13/cifar100-20t/lwf/adam0/separate/acc}\,{\scriptsize$\pm$\pn{e13/cifar100-20t/lwf/adam0/separate/accsd}} & \pn{e13/cifar100-20t/lwf/adam0/shared/probe}\,{\scriptsize$\pm$\pn{e13/cifar100-20t/lwf/adam0/shared/probesd}} & \pn{e13/cifar100-20t/lwf/adam0/shared_reinit/probe}\,{\scriptsize$\pm$\pn{e13/cifar100-20t/lwf/adam0/shared_reinit/probesd}} & \pn{e13/cifar100-20t/lwf/adam0/separate/probe}\,{\scriptsize$\pm$\pn{e13/cifar100-20t/lwf/adam0/separate/probesd}} \\
LwF & Adam + L2 $10^{-4}$ & \pn{e13/cifar100-20t/lwf/adaml21e-4/shared/acc}\,{\scriptsize$\pm$\pn{e13/cifar100-20t/lwf/adaml21e-4/shared/accsd}} & \pn{e13/cifar100-20t/lwf/adaml21e-4/shared_reinit/acc}\,{\scriptsize$\pm$\pn{e13/cifar100-20t/lwf/adaml21e-4/shared_reinit/accsd}} & \pn{e13/cifar100-20t/lwf/adaml21e-4/separate/acc}\,{\scriptsize$\pm$\pn{e13/cifar100-20t/lwf/adaml21e-4/separate/accsd}} & \pn{e13/cifar100-20t/lwf/adaml21e-4/shared/probe}\,{\scriptsize$\pm$\pn{e13/cifar100-20t/lwf/adaml21e-4/shared/probesd}} & \pn{e13/cifar100-20t/lwf/adaml21e-4/shared_reinit/probe}\,{\scriptsize$\pm$\pn{e13/cifar100-20t/lwf/adaml21e-4/shared_reinit/probesd}} & \pn{e13/cifar100-20t/lwf/adaml21e-4/separate/probe}\,{\scriptsize$\pm$\pn{e13/cifar100-20t/lwf/adaml21e-4/separate/probesd}} \\
LwF & Adam + L2 $5{\times}10^{-4}$ & \pn{e13/cifar100-20t/lwf/adaml25e-4/shared/acc}\,{\scriptsize$\pm$\pn{e13/cifar100-20t/lwf/adaml25e-4/shared/accsd}} & \pn{e13/cifar100-20t/lwf/adaml25e-4/shared_reinit/acc}\,{\scriptsize$\pm$\pn{e13/cifar100-20t/lwf/adaml25e-4/shared_reinit/accsd}} & \pn{e13/cifar100-20t/lwf/adaml25e-4/separate/acc}\,{\scriptsize$\pm$\pn{e13/cifar100-20t/lwf/adaml25e-4/separate/accsd}} & \pn{e13/cifar100-20t/lwf/adaml25e-4/shared/probe}\,{\scriptsize$\pm$\pn{e13/cifar100-20t/lwf/adaml25e-4/shared/probesd}} & \pn{e13/cifar100-20t/lwf/adaml25e-4/shared_reinit/probe}\,{\scriptsize$\pm$\pn{e13/cifar100-20t/lwf/adaml25e-4/shared_reinit/probesd}} & \pn{e13/cifar100-20t/lwf/adaml25e-4/separate/probe}\,{\scriptsize$\pm$\pn{e13/cifar100-20t/lwf/adaml25e-4/separate/probesd}} \\
\bottomrule
\end{tabular}

\end{table}

A shared head also contains the rows of tasks that have not started. They receive zero-tensor gradients too, so
under coupled Adam they are decayed to zero before their task begins, and every new task starts from a collapsed
head. This explains a puzzle in Table~\ref{tab:benchmark}: without protection, the shared head lowers the
\emph{probe} accuracy, a property of the backbone, relative to separate heads
(\pn{e13/cifar100-20t/uniform/adaml21e-4/shared/probe}\% vs \pn{e13/cifar100-20t/uniform/adaml21e-4/separate/probe}\%
at $\lambda=10^{-4}$). Re-initialising each task's rows when the task starts (Table~\ref{tab:reinit}) restores the
probe to \pn{e13/cifar100-20t/uniform/adaml21e-4/shared_reinit/probe}\%, the separate-head value. The same control
raises LwF's final accuracy from \pn{e13/cifar100-20t/lwf/adaml21e-4/shared/acc}\% to
\pn{e13/cifar100-20t/lwf/adaml21e-4/shared_reinit/acc}\% (Adam without decay:
\pn{e13/cifar100-20t/lwf/adam0/shared/acc}\%). In LwF all heads are in the graph, so future rows are
pre-erased whatever the head layout, which is why separate heads do not help LwF
(\pn{e13/cifar100-20t/lwf/adaml21e-4/separate/acc}\%). Why a collapsed starting head harms the backbone is open;
one candidate is that the backbone's early updates in each task pass through near-zero head rows. Pre-erasure
accumulates with the number of tasks that precede a task, which matches the growth with sequence
length in Section~\ref{sec:length}.

\subsection{Optimiser state across task boundaries}
\label{sec:state}

\begin{table}[t]
\centering
\caption{Optimiser state, 20-task Split CIFAR-100, shared head, 10 seeds (5 with re-initialisation).
\emph{reset}: a new optimiser at every task (our default); \emph{keep}: one optimiser for the run, Adam's moment
estimates carried across tasks. Old-head norm: mean over past tasks, and for the most recent past task only.}
\label{tab:state}
\scriptsize\setlength{\tabcolsep}{3pt}
\begin{tabular}{llcccccc}
\toprule
 & & \multicolumn{2}{c}{Final accuracy} & \multicolumn{2}{c}{Old-head norm (mean)} & \multicolumn{2}{c}{Old-head norm (last old task)} \\
\cmidrule(lr){3-4}\cmidrule(lr){5-6}\cmidrule(lr){7-8}
Method & Optimizer & reset & keep & reset & keep & reset & keep \\
\midrule
Fine-tune & Adam, no decay & \pn{e13/cifar100-20t/uniform/adam0/shared/acc}\,{\scriptsize$\pm$\pn{e13/cifar100-20t/uniform/adam0/shared/accsd}} & \pn{e13/cifar100-20t-keep/uniform/adam0/shared/acc}\,{\scriptsize$\pm$\pn{e13/cifar100-20t-keep/uniform/adam0/shared/accsd}} & \pn{e13/cifar100-20t/uniform/adam0/shared/norm} & \pn{e13/cifar100-20t-keep/uniform/adam0/shared/norm} & \pn{e13/cifar100-20t/uniform/adam0/shared/normlast} & \pn{e13/cifar100-20t-keep/uniform/adam0/shared/normlast} \\
Fine-tune & Adam + L2 $10^{-4}$ & \pn{e13/cifar100-20t/uniform/adaml21e-4/shared/acc}\,{\scriptsize$\pm$\pn{e13/cifar100-20t/uniform/adaml21e-4/shared/accsd}} & \pn{e13/cifar100-20t-keep/uniform/adaml21e-4/shared/acc}\,{\scriptsize$\pm$\pn{e13/cifar100-20t-keep/uniform/adaml21e-4/shared/accsd}} & \pn{e13/cifar100-20t/uniform/adaml21e-4/shared/norm} & \pn{e13/cifar100-20t-keep/uniform/adaml21e-4/shared/norm} & \pn{e13/cifar100-20t/uniform/adaml21e-4/shared/normlast} & \pn{e13/cifar100-20t-keep/uniform/adaml21e-4/shared/normlast} \\
Fine-tune & AdamW 0.05 & \pn{e13/cifar100-20t/uniform/adamw0.05/shared/acc}\,{\scriptsize$\pm$\pn{e13/cifar100-20t/uniform/adamw0.05/shared/accsd}} & \pn{e13/cifar100-20t-keep/uniform/adamw0.05/shared/acc}\,{\scriptsize$\pm$\pn{e13/cifar100-20t-keep/uniform/adamw0.05/shared/accsd}} & \pn{e13/cifar100-20t/uniform/adamw0.05/shared/norm} & \pn{e13/cifar100-20t-keep/uniform/adamw0.05/shared/norm} & \pn{e13/cifar100-20t/uniform/adamw0.05/shared/normlast} & \pn{e13/cifar100-20t-keep/uniform/adamw0.05/shared/normlast} \\
ER & Adam, no decay & \pn{e13/cifar100-20t/er/adam0/shared/acc}\,{\scriptsize$\pm$\pn{e13/cifar100-20t/er/adam0/shared/accsd}} & \pn{e13/cifar100-20t-keep/er/adam0/shared/acc}\,{\scriptsize$\pm$\pn{e13/cifar100-20t-keep/er/adam0/shared/accsd}} & \pn{e13/cifar100-20t/er/adam0/shared/norm} & \pn{e13/cifar100-20t-keep/er/adam0/shared/norm} & \pn{e13/cifar100-20t/er/adam0/shared/normlast} & \pn{e13/cifar100-20t-keep/er/adam0/shared/normlast} \\
ER & Adam + L2 $10^{-4}$ & \pn{e13/cifar100-20t/er/adaml21e-4/shared/acc}\,{\scriptsize$\pm$\pn{e13/cifar100-20t/er/adaml21e-4/shared/accsd}} & \pn{e13/cifar100-20t-keep/er/adaml21e-4/shared/acc}\,{\scriptsize$\pm$\pn{e13/cifar100-20t-keep/er/adaml21e-4/shared/accsd}} & \pn{e13/cifar100-20t/er/adaml21e-4/shared/norm} & \pn{e13/cifar100-20t-keep/er/adaml21e-4/shared/norm} & \pn{e13/cifar100-20t/er/adaml21e-4/shared/normlast} & \pn{e13/cifar100-20t-keep/er/adaml21e-4/shared/normlast} \\
ER & AdamW 0.05 & \pn{e13/cifar100-20t/er/adamw0.05/shared/acc}\,{\scriptsize$\pm$\pn{e13/cifar100-20t/er/adamw0.05/shared/accsd}} & \pn{e13/cifar100-20t-keep/er/adamw0.05/shared/acc}\,{\scriptsize$\pm$\pn{e13/cifar100-20t-keep/er/adamw0.05/shared/accsd}} & \pn{e13/cifar100-20t/er/adamw0.05/shared/norm} & \pn{e13/cifar100-20t-keep/er/adamw0.05/shared/norm} & \pn{e13/cifar100-20t/er/adamw0.05/shared/normlast} & \pn{e13/cifar100-20t-keep/er/adamw0.05/shared/normlast} \\
LwF & Adam, no decay & \pn{e13/cifar100-20t/lwf/adam0/shared/acc}\,{\scriptsize$\pm$\pn{e13/cifar100-20t/lwf/adam0/shared/accsd}} & \pn{e13/cifar100-20t-keep/lwf/adam0/shared/acc}\,{\scriptsize$\pm$\pn{e13/cifar100-20t-keep/lwf/adam0/shared/accsd}} & \pn{e13/cifar100-20t/lwf/adam0/shared/norm} & \pn{e13/cifar100-20t-keep/lwf/adam0/shared/norm} & \pn{e13/cifar100-20t/lwf/adam0/shared/normlast} & \pn{e13/cifar100-20t-keep/lwf/adam0/shared/normlast} \\
LwF & Adam + L2 $10^{-4}$ & \pn{e13/cifar100-20t/lwf/adaml21e-4/shared/acc}\,{\scriptsize$\pm$\pn{e13/cifar100-20t/lwf/adaml21e-4/shared/accsd}} & \pn{e13/cifar100-20t-keep/lwf/adaml21e-4/shared/acc}\,{\scriptsize$\pm$\pn{e13/cifar100-20t-keep/lwf/adaml21e-4/shared/accsd}} & \pn{e13/cifar100-20t/lwf/adaml21e-4/shared/norm} & \pn{e13/cifar100-20t-keep/lwf/adaml21e-4/shared/norm} & \pn{e13/cifar100-20t/lwf/adaml21e-4/shared/normlast} & \pn{e13/cifar100-20t-keep/lwf/adaml21e-4/shared/normlast} \\
LwF & AdamW 0.05 & \pn{e13/cifar100-20t/lwf/adamw0.05/shared/acc}\,{\scriptsize$\pm$\pn{e13/cifar100-20t/lwf/adamw0.05/shared/accsd}} & \pn{e13/cifar100-20t-keep/lwf/adamw0.05/shared/acc}\,{\scriptsize$\pm$\pn{e13/cifar100-20t-keep/lwf/adamw0.05/shared/accsd}} & \pn{e13/cifar100-20t/lwf/adamw0.05/shared/norm} & \pn{e13/cifar100-20t-keep/lwf/adamw0.05/shared/norm} & \pn{e13/cifar100-20t/lwf/adamw0.05/shared/normlast} & \pn{e13/cifar100-20t-keep/lwf/adamw0.05/shared/normlast} \\
\bottomrule
\end{tabular}

\end{table}

Many codebases keep one optimiser for the whole run (CGLB does). After a reset, an inactive row is in case~(b)
of Proposition~\ref{prop:silent} from the first step of the next task, and over one 180-step task the
learning-rate budget exceeds the initial scale of the head's elements, consistent with the most recent past head
being fully erased after a single task. With the state kept, $\hat v$ still remembers the row's own task
gradients, so $h_2\gg1$ and the step is far below $\eta$; $h_2$ decays with time constant $1/(1-\beta_2)=1000$
steps. \ref{app:prop} turns this into a prediction for each element: at constant $\eta$ its magnitude halves after
\begin{equation}
s_{1/2}=\frac{2}{1-\beta_2}\ln\Bigl(1+\frac{(1-\beta_2)\,g_{\rm old}\ln2}{2\eta\lambda}\Bigr)
\label{eq:halflife}
\end{equation}
steps, with $g_{\rm old}=\sqrt{\hat v}$ at the switch, about 5{,}800 steps for old gradients a thousand times
larger than $\lambda|w|$.

\paragraph{The predicted onset, measured} E16 continues the Phase-1 optimiser for
\pn{e16/layeredav/lam0.0001/keep/steps} steps at constant $\eta$ and logs every element of the old rows
(Table~\ref{tab:e16}). With a reset the rows are gone within the first thousand steps and Phase-1 accuracy falls to
\pn{e16/layeredav/lam0.0001/reset/p1end}\%. With the state kept they shrink slowly and then collapse, and each
element's half-life matches the prediction from its own $\hat v$: the median ratio of measured to predicted is
\pn{e16/layeredav/lam0.0001/keep/mop} at $\lambda=10^{-4}$ and \pn{e16/layeredav/lam0.0005/keep/mop} at
$5\times10^{-4}$, with \pn{e16/layeredav/lam0.0001/keep/w15}\% and \pn{e16/layeredav/lam0.0005/keep/w15}\% of
elements within a factor of 1.5 (elements that halve within 100 steps, before the first moment has forgotten
Phase~1, are excluded). The predicted norm of the old rows tracks the measured one at every logged step. Kept
state delays erasure rather than preventing it: at $\lambda=5\times10^{-4}$ Phase-1 accuracy ends at chance,
\pn{e16/layeredav/lam0.0005/keep/p1end}\%, against \pn{e16/layeredav/lam0.0005/adamwkeep/p1end}\% with AdamW and its
state kept, under which no element halves.

\begin{table}[t]
\centering
\caption{Kept optimiser state (E16): LayeredNet, Phase~2 at constant learning rate after Adam + L2 Phase~1,
\pn{e16/layeredav/lam0.0001/keep/n} seeds. \emph{halved}: fraction of old-row elements whose magnitude halves
within Phase~2. \emph{measured/predicted}: median over elements of the measured half-life divided by
Eq.~\eqref{eq:halflife}. Norm columns: old-row norm relative to the switch after the given number of steps,
measured (predicted).}
\label{tab:e16}
\scriptsize\setlength{\tabcolsep}{3pt}
\begin{tabular}{llcccccccc}
\toprule
$\lambda$ & Phase-2 state & halved & measured/predicted & within $1.5\times$ & Spearman $\rho$ & P1 acc at end & norm @ 1000 & norm @ 2500 & norm @ 5000 \\
\midrule
$10^{-4}$ & reset & \pn{e16/layeredav/lam0.0001/reset/halved}\% & -- & -- & -- & \pn{e16/layeredav/lam0.0001/reset/p1end}\,{\scriptsize$\pm$\pn{e16/layeredav/lam0.0001/reset/p1endsd}} & \pn{e16/layeredav/lam0.0001/reset/norm1000} & \pn{e16/layeredav/lam0.0001/reset/norm2500} & \pn{e16/layeredav/lam0.0001/reset/norm5000} \\
 & kept & \pn{e16/layeredav/lam0.0001/keep/halved}\% & \pn{e16/layeredav/lam0.0001/keep/mop} & \pn{e16/layeredav/lam0.0001/keep/w15}\% & \pn{e16/layeredav/lam0.0001/keep/rho} & \pn{e16/layeredav/lam0.0001/keep/p1end}\,{\scriptsize$\pm$\pn{e16/layeredav/lam0.0001/keep/p1endsd}} & \pn{e16/layeredav/lam0.0001/keep/norm1000} (\pn{e16/layeredav/lam0.0001/keep/pred1000}) & \pn{e16/layeredav/lam0.0001/keep/norm2500} (\pn{e16/layeredav/lam0.0001/keep/pred2500}) & \pn{e16/layeredav/lam0.0001/keep/norm5000} (\pn{e16/layeredav/lam0.0001/keep/pred5000}) \\
 & kept, AdamW & \pn{e16/layeredav/lam0.0001/adamwkeep/halved}\% & -- & -- & -- & \pn{e16/layeredav/lam0.0001/adamwkeep/p1end}\,{\scriptsize$\pm$\pn{e16/layeredav/lam0.0001/adamwkeep/p1endsd}} & \pn{e16/layeredav/lam0.0001/adamwkeep/norm1000} & \pn{e16/layeredav/lam0.0001/adamwkeep/norm2500} & \pn{e16/layeredav/lam0.0001/adamwkeep/norm5000} \\
\midrule
$5{\times}10^{-4}$ & reset & \pn{e16/layeredav/lam0.0005/reset/halved}\% & -- & -- & -- & \pn{e16/layeredav/lam0.0005/reset/p1end}\,{\scriptsize$\pm$\pn{e16/layeredav/lam0.0005/reset/p1endsd}} & \pn{e16/layeredav/lam0.0005/reset/norm1000} & \pn{e16/layeredav/lam0.0005/reset/norm2500} & \pn{e16/layeredav/lam0.0005/reset/norm5000} \\
 & kept & \pn{e16/layeredav/lam0.0005/keep/halved}\% & \pn{e16/layeredav/lam0.0005/keep/mop} & \pn{e16/layeredav/lam0.0005/keep/w15}\% & \pn{e16/layeredav/lam0.0005/keep/rho} & \pn{e16/layeredav/lam0.0005/keep/p1end}\,{\scriptsize$\pm$\pn{e16/layeredav/lam0.0005/keep/p1endsd}} & \pn{e16/layeredav/lam0.0005/keep/norm1000} (\pn{e16/layeredav/lam0.0005/keep/pred1000}) & \pn{e16/layeredav/lam0.0005/keep/norm2500} (\pn{e16/layeredav/lam0.0005/keep/pred2500}) & \pn{e16/layeredav/lam0.0005/keep/norm5000} (\pn{e16/layeredav/lam0.0005/keep/pred5000}) \\
 & kept, AdamW & \pn{e16/layeredav/lam0.0005/adamwkeep/halved}\% & -- & -- & -- & \pn{e16/layeredav/lam0.0005/adamwkeep/p1end}\,{\scriptsize$\pm$\pn{e16/layeredav/lam0.0005/adamwkeep/p1endsd}} & \pn{e16/layeredav/lam0.0005/adamwkeep/norm1000} & \pn{e16/layeredav/lam0.0005/adamwkeep/norm2500} & \pn{e16/layeredav/lam0.0005/adamwkeep/norm5000} \\
\bottomrule
\end{tabular}

\end{table}

\paragraph{The benchmark with the state kept} Our 20-task runs last about 3{,}600 steps, so with the state
kept old heads keep their norm (Table~\ref{tab:state}; ratio
\pn{e13/cifar100-20t-keep/uniform/adaml21e-4/shared/norm} without protection, against
\pn{e13/cifar100-20t/uniform/adaml21e-4/shared/norm} after resets). Old-head erasure thus needs fresh optimiser
state, which many task-by-task training loops create, or a run long enough for Adam to forget the old gradients.
Coupled decay still costs accuracy with the state kept:
\pn{e13d/cifar100-20t-keep/er/shared/adaml21e-4-vs-adamw0.05/acc/diff} points for ER
(CI \pn{e13d/cifar100-20t-keep/er/shared/adaml21e-4-vs-adamw0.05/acc/ci}) and
\pn{e13d/cifar100-20t-keep/lwf/shared/adaml21e-4-vs-adamw0.05/acc/diff} for LwF
(CI \pn{e13d/cifar100-20t-keep/lwf/shared/adaml21e-4-vs-adamw0.05/acc/ci}), ten seeds each. Re-initialising each
task's rows, which removed the whole probe gap after resets, does little here (LwF
\pn{e13/cifar100-20t-keep/lwf/adaml21e-4/shared/acc}\% to \pn{e13/cifar100-20t-keep/lwf/adaml21e-4/shared_reinit/acc}\%,
still \pn{e13d/cifar100-20t-keep/lwf/shared_reinit/adaml21e-4-vs-adamw0.05/acc/diff} points below AdamW), so with
the state kept the remaining cost is mostly not in the head. Keeping the state also raises accuracy for every
optimiser (ER with AdamW: \pn{e13/cifar100-20t-keep/er/adamw0.05/shared/acc}\% against
\pn{e13/cifar100-20t/er/adamw0.05/shared/acc}\%), so it is itself an unreported protocol variable.

\section{A candidate second route: decay on silent backbone parameters}
\label{sec:backbone}

Head erasure does not explain the cost with separate heads or with replay, where old rows receive gradients.
This section tests whether decay on gradient-silent backbone parameters explains part of it. We use the two-phase protocol with separate
heads cleared to \texttt{None}, so that the head is untouched, and measure \emph{feature loss}: the drop of a
Phase-1 linear probe on the deepest layer between the end of Phase 1 and the end of Phase 2.

\paragraph{Causal test} We compare Adam + L2 with a variant that masks the decay on \emph{silent} elements,
those with $|g|<\lambda|w|$ at that step, with an identical optimiser otherwise (\emph{masked}), and with a
variant that decays only the silent elements (\emph{silent-only}). If decay on silent elements causes the extra
feature loss, masking should remove it and silent-only decay should reproduce it. Elements near the
threshold do not take $\eta$-sized steps, so the mask is a coarse intervention. To avoid an optimiser switch at
the task boundary, Phase~1 uses the same Adam + L2 as Phase~2 where possible. Before running, we fixed a decision
rule: decay on silent elements counts as a mechanism at a given $\lambda$ only if masking reduces feature loss by at least
0.02 (2 points of probe accuracy) in every seed and closes at least half of the gap between Adam + L2 and AdamW.

\paragraph{Results (Supplementary Table~\sref{tab:e12})} For ResNet-18 at $\lambda=10^{-3}$, masking reduces deepest-layer
feature loss by \pn{e12d/e12/resnet18c10050/adaml20.001/wd0.001/adaml2-vs-adaml2masked/diff} points
(95\% CI \pn{e12d/e12/resnet18c10050/adaml20.001/wd0.001/adaml2-vs-adaml2masked/ci}, lower in
\pn{e12d/e12/resnet18c10050/adaml20.001/wd0.001/adaml2-vs-adaml2masked/wins} seeds) and closes
\pn{e12d/e12/resnet18c10050/adaml20.001/wd0.001/closed}\% of the gap to AdamW with
$\lambda=\pn{e12d/e12/resnet18c10050/adaml20.001/wd0.001/closedref}$, which meets the second criterion. The first
it narrowly misses: the reduction reaches 2 points in
\pn{e12d/e12/resnet18c10050/adaml20.001/wd0.001/rule/nclear} of
\pn{e12d/e12/resnet18c10050/adaml20.001/wd0.001/rule/n} seeds, the smallest being
\pn{e12d/e12/resnet18c10050/adaml20.001/wd0.001/rule/minred}. By the rule we fixed, silent-element decay is
therefore not established as a mechanism even at this strength, although the paired interval excludes zero. Silent-only decay and masked decay cannot be distinguished
(difference \pn{e12d/e12/resnet18c10050/adaml20.001/wd0.001/adaml2silentonly-vs-adaml2masked/diff}, CI
\pn{e12d/e12/resnet18c10050/adaml20.001/wd0.001/adaml2silentonly-vs-adaml2masked/ci}), consistent with
silent and active decay contributing comparable amounts at this strength. The effect
does not extend to smaller $\lambda$: masking closes
\pn{e12d/e12/resnet18c10050/adaml20.0005/wd0.0005/closed}\% of the gap at $5\times10^{-4}$,
\pn{e12d/e12/resnet18c10050/sgd0.0001/wd0.0003/closed}\% at $3\times10^{-4}$ and
\pn{e12d/e12/resnet18c10050/sgd0.0001/wd0.0002/closed}\% at $2\times10^{-4}$, and its effect is not distinguishable from zero (at $5\times10^{-4}$:
\pn{e12d/e12/resnet18c10050/adaml20.0005/wd0.0005/adaml2-vs-adaml2masked/diff} points, CI
\pn{e12d/e12/resnet18c10050/adaml20.0005/wd0.0005/adaml2-vs-adaml2masked/ci}). Where it acts, the shrinkage is selective at the parameter level: at $\lambda=10^{-3}$, the BatchNorm scales of units that were important
in Phase~1 and silent in Phase~2 end at \pn{e12/resnet18c10050/adaml20.001/adaml2-wd0.001/bnimpsilent} of their
starting value under Adam + L2 and at \pn{e12/resnet18c10050/adaml20.001/adaml2masked-wd0.001/bnimpsilent} with
masking. In LayeredNet masking closes only \pn{e12d/e12/layeredav/adaml20.001/wd0.001/closed}\% at
$\lambda=10^{-3}$, and silent-only decay hurts less than masked decay in every seed: there most of the excess comes from decay on
active weights.

\paragraph{Decoupled decay causes no extra feature loss} With the same Phase-1 training, AdamW at
$\lambda=0.05$ loses \pn{e12/resnet18c10050/adaml20.001/adamw-wd0.05/fl} points of probe accuracy and Adam without
decay \pn{e12/resnet18c10050/adaml20.001/adam-wd0/fl} in ResNet-18, against
\pn{e12/resnet18c10050/adaml20.001/adaml2-wd0.001/fl} for Adam + L2 at $10^{-3}$. Coupled versus decoupled is the
robust contrast; silent-element decay explains no detectable part of it at $\lambda\le3\times10^{-4}$, and at
$10^{-3}$ about half, short of our decision rule. Silence here is defined from gradients, not activations, so these are not dormant units in the
sense of \citet{sokar2023dormant}.

\paragraph{The remainder: a hypothesis} What masking does not remove, and most of the effect at small
$\lambda$, is decay acting on weights the current task uses. The CGLB experiment of Section~\ref{sec:audit} points
the same way on a different architecture: there, masking the decay on zero-gradient parameters recovers only about
a quarter of a much larger cost. One candidate is the account of \citet{kosson2024rotational}: under
coupled L2 Adam a neuron's equilibrium norm depends on its gradient magnitude, so after a task switch neurons rotate
at unequal rates, an imbalance AdamW and SGD do not have. Testing it requires per-neuron angular updates, which we
leave to future work.

\section{The cost in published code}
\label{sec:audit}

\paragraph{A published benchmark} CGLB \citep{zhang2022cglb} is a benchmark for continual graph learning. Its
node-classification baselines create one \texttt{Adam(\ldots,} \texttt{weight\_decay=args.weight\_decay)} for the whole
run, with a default decay of $5\times10^{-4}$, and in the task-incremental scenario each task's loss uses a slice of
one shared output layer (\texttt{output[:, offset1:offset2]}), so old and future rows receive zero-tensor
gradients. We reran CGLB's own code on CoraFull-CL (GCN, 35 two-class tasks, its published setting) with five
independent seeds and four optimiser settings, changing nothing else: the default, no decay, AdamW with $\lambda=0.05$, and the default with the decay masked on elements
whose gradient is exactly zero (Table~\ref{tab:cglb}). CGLB saves the model after every task, which lets us restore
each old task's output rows and apply the decomposition of Eq.~\eqref{eq:decomp} to the benchmark's own
checkpoints; the end-of-run accuracies we recompute match CGLB's reported matrices in every run.

\begin{table}[t]
\centering
\caption{CGLB rerun on CoraFull-CL with its own code, task-incremental (2 classes per task, chance 50\%),
\pn{cglb2/bare/default/n} independent seeds per row. AP: average performance (\%); AF: average forgetting in CGLB's
convention (points, negative is forgetting). End head, restored head and probe: mean accuracy on old tasks at the
end of the run with the final output rows, with each task's rows restored to their values after that task, and
with a linear probe refit on the final features. Old-row norm: end of run over end of task. \emph{masked}: the
default decay applied only where the gradient is non-zero.}
\label{tab:cglb}
\scriptsize\setlength{\tabcolsep}{3pt}
\begin{tabular}{llcccccc}
\toprule
Method & Optimiser & AP & AF & end head & restored head & final-feature probe & old-row norm \\
\midrule
Fine-tune & Adam + L2 $5{\times}10^{-4}$ (default) & \pn{cglb2/bare/default/ap}\,{\scriptsize$\pm$\pn{cglb2/bare/default/apsd}} & \pn{cglb2/bare/default/af}\,{\scriptsize$\pm$\pn{cglb2/bare/default/afsd}} & \pn{cglb2/bare/default/end}\,{\scriptsize$\pm$\pn{cglb2/bare/default/endsd}} & \pn{cglb2/bare/default/restored}\,{\scriptsize$\pm$\pn{cglb2/bare/default/restoredsd}} & \pn{cglb2/bare/default/probefinal}\,{\scriptsize$\pm$\pn{cglb2/bare/default/probefinalsd}} & \pn{cglb2/bare/default/norm} \\
 & Adam, no decay & \pn{cglb2/bare/nodecay/ap}\,{\scriptsize$\pm$\pn{cglb2/bare/nodecay/apsd}} & \pn{cglb2/bare/nodecay/af}\,{\scriptsize$\pm$\pn{cglb2/bare/nodecay/afsd}} & \pn{cglb2/bare/nodecay/end}\,{\scriptsize$\pm$\pn{cglb2/bare/nodecay/endsd}} & \pn{cglb2/bare/nodecay/restored}\,{\scriptsize$\pm$\pn{cglb2/bare/nodecay/restoredsd}} & \pn{cglb2/bare/nodecay/probefinal}\,{\scriptsize$\pm$\pn{cglb2/bare/nodecay/probefinalsd}} & \pn{cglb2/bare/nodecay/norm} \\
 & AdamW 0.05 & \pn{cglb2/bare/adamw/ap}\,{\scriptsize$\pm$\pn{cglb2/bare/adamw/apsd}} & \pn{cglb2/bare/adamw/af}\,{\scriptsize$\pm$\pn{cglb2/bare/adamw/afsd}} & \pn{cglb2/bare/adamw/end}\,{\scriptsize$\pm$\pn{cglb2/bare/adamw/endsd}} & \pn{cglb2/bare/adamw/restored}\,{\scriptsize$\pm$\pn{cglb2/bare/adamw/restoredsd}} & \pn{cglb2/bare/adamw/probefinal}\,{\scriptsize$\pm$\pn{cglb2/bare/adamw/probefinalsd}} & \pn{cglb2/bare/adamw/norm} \\
 & Adam + L2, masked & \pn{cglb2/bare/masked/ap}\,{\scriptsize$\pm$\pn{cglb2/bare/masked/apsd}} & \pn{cglb2/bare/masked/af}\,{\scriptsize$\pm$\pn{cglb2/bare/masked/afsd}} & \pn{cglb2/bare/masked/end}\,{\scriptsize$\pm$\pn{cglb2/bare/masked/endsd}} & \pn{cglb2/bare/masked/restored}\,{\scriptsize$\pm$\pn{cglb2/bare/masked/restoredsd}} & \pn{cglb2/bare/masked/probefinal}\,{\scriptsize$\pm$\pn{cglb2/bare/masked/probefinalsd}} & \pn{cglb2/bare/masked/norm} \\
\midrule
LwF & Adam + L2 $5{\times}10^{-4}$ (default) & \pn{cglb2/lwf/default/ap}\,{\scriptsize$\pm$\pn{cglb2/lwf/default/apsd}} & \pn{cglb2/lwf/default/af}\,{\scriptsize$\pm$\pn{cglb2/lwf/default/afsd}} & \pn{cglb2/lwf/default/end}\,{\scriptsize$\pm$\pn{cglb2/lwf/default/endsd}} & \pn{cglb2/lwf/default/restored}\,{\scriptsize$\pm$\pn{cglb2/lwf/default/restoredsd}} & \pn{cglb2/lwf/default/probefinal}\,{\scriptsize$\pm$\pn{cglb2/lwf/default/probefinalsd}} & \pn{cglb2/lwf/default/norm} \\
 & Adam, no decay & \pn{cglb2/lwf/nodecay/ap}\,{\scriptsize$\pm$\pn{cglb2/lwf/nodecay/apsd}} & \pn{cglb2/lwf/nodecay/af}\,{\scriptsize$\pm$\pn{cglb2/lwf/nodecay/afsd}} & \pn{cglb2/lwf/nodecay/end}\,{\scriptsize$\pm$\pn{cglb2/lwf/nodecay/endsd}} & \pn{cglb2/lwf/nodecay/restored}\,{\scriptsize$\pm$\pn{cglb2/lwf/nodecay/restoredsd}} & \pn{cglb2/lwf/nodecay/probefinal}\,{\scriptsize$\pm$\pn{cglb2/lwf/nodecay/probefinalsd}} & \pn{cglb2/lwf/nodecay/norm} \\
 & AdamW 0.05 & \pn{cglb2/lwf/adamw/ap}\,{\scriptsize$\pm$\pn{cglb2/lwf/adamw/apsd}} & \pn{cglb2/lwf/adamw/af}\,{\scriptsize$\pm$\pn{cglb2/lwf/adamw/afsd}} & \pn{cglb2/lwf/adamw/end}\,{\scriptsize$\pm$\pn{cglb2/lwf/adamw/endsd}} & \pn{cglb2/lwf/adamw/restored}\,{\scriptsize$\pm$\pn{cglb2/lwf/adamw/restoredsd}} & \pn{cglb2/lwf/adamw/probefinal}\,{\scriptsize$\pm$\pn{cglb2/lwf/adamw/probefinalsd}} & \pn{cglb2/lwf/adamw/norm} \\
 & Adam + L2, masked & \pn{cglb2/lwf/masked/ap}\,{\scriptsize$\pm$\pn{cglb2/lwf/masked/apsd}} & \pn{cglb2/lwf/masked/af}\,{\scriptsize$\pm$\pn{cglb2/lwf/masked/afsd}} & \pn{cglb2/lwf/masked/end}\,{\scriptsize$\pm$\pn{cglb2/lwf/masked/endsd}} & \pn{cglb2/lwf/masked/restored}\,{\scriptsize$\pm$\pn{cglb2/lwf/masked/restoredsd}} & \pn{cglb2/lwf/masked/probefinal}\,{\scriptsize$\pm$\pn{cglb2/lwf/masked/probefinalsd}} & \pn{cglb2/lwf/masked/norm} \\
\bottomrule
\end{tabular}

\end{table}

\paragraph{A large cost} At the default, the unprotected baseline reaches \pn{cglb2/bare/default/ap}\%, close to
the published baseline (58.0\% \citep[Table~3]{zhang2022cglb}). Without decay it reaches
\pn{cglb2/bare/nodecay/ap}\% (\pn{cglb2d/bare/default-vs-nodecay/ap/diff} points for the default, CI
\pn{cglb2d/bare/default-vs-nodecay/ap/ci}), and its average forgetting falls from \pn{cglb2/bare/default/afabs} to
\pn{cglb2/bare/nodecay/afabs} points. LwF moves the same way, from \pn{cglb2/lwf/default/ap}\% to
\pn{cglb2/lwf/nodecay/ap}\% (\pn{cglb2d/lwf/default-vs-nodecay/ap/diff} points, CI
\pn{cglb2d/lwf/default-vs-nodecay/ap/ci}). In both, the optimiser setting accounts for most of the forgetting the
benchmark reports. AdamW recovers most of the loss
but stays \pn{cglb2d/bare/adamw-vs-nodecay/ap/diff} and \pn{cglb2d/lwf/adamw-vs-nodecay/ap/diff} points below no
decay: here any decay costs something, and the coupled form far more.

\paragraph{Not head erasure} The decomposition shows that the cost here is not the mechanism of
Section~\ref{sec:head}. The old rows do shrink (old-row norm \pn{cglb2/bare/default/norm}), as expected after the many thousand steps
of a 35-task run, but restoring them changes nothing:
\pn{cglb2/bare/default/end}\% with the final rows and \pn{cglb2/bare/default/restored}\% with the restored ones
(paired difference \pn{cglb2/bare/default/erasurepair/diff}, CI \pn{cglb2/bare/default/erasurepair/ci}). CGLB's
output layer has no bias, and each task-incremental decision is between two rows, so shrinking a task's rows
together barely changes its predictions. The features, meanwhile, still encode the old tasks: a refit probe reaches
\pn{cglb2/bare/default/probefinal}\% (\pn{cglb2/bare/nodecay/probefinal}\% without decay). The loss is misfit between
old rows and features that have moved, the middle term of Eq.~\eqref{eq:decomp}:
\pn{cglb2/bare/default/misfit} points under the default against \pn{cglb2/bare/nodecay/misfit} without decay.

\paragraph{Mostly through parameters with gradients} Masking the decay on zero-gradient elements, which protects
the inactive rows (old-row norm \pn{cglb2/bare/masked/norm}) and any input weights the current task leaves exactly
silent, recovers only \pn{cglb2/bare/masked/recovered}\% of the cost for the baseline and
\pn{cglb2/lwf/masked/recovered}\% for LwF (\pn{cglb2d/bare/default-vs-masked/ap/diff} and
\pn{cglb2d/lwf/default-vs-masked/ap/diff} points, CIs \pn{cglb2d/bare/default-vs-masked/ap/ci} and
\pn{cglb2d/lwf/default-vs-masked/ap/ci}). The rest comes from coupled decay acting on parameters that do receive
gradients, the same route as the backbone remainder of Section~\ref{sec:backbone}. One untested explanation is
that weights for rare words in CoraFull's sparse bag-of-words features receive small but non-zero gradients, which
coupled decay treats almost like zero ones. The CGLB result therefore shows that the
choice between coupled and decoupled decay can account for most of a benchmark's reported forgetting even where head
erasure is not the cause.

\paragraph{Other public code} To see whether the trigger is confined to one benchmark, we scanned the code of
the repositories linked from a curated list of continual-learning papers
\citep{xialeiliu_awesome_incremental_learning}, plus well-known baselines, for \texttt{torch.optim.Adam} with a
non-zero decay, and read the flagged training code (Supplementary Section~\sref{app:audit}; every repository and verdict is listed in Supplementary Data~1). Coupled Adam decay at
$\lambda\ge10^{-4}$ appears in main or baseline training of \pn{audit/confirmedmain} repositories. In CGLB, two graph methods that ship its baselines and a federated method that masks every logit outside the
current task, it reaches output rows that receive zero-tensor gradients, the conditions for head erasure; as CGLB
shows, what that costs depends on the rest of the training loop. Elsewhere it acts only on parameters that receive
real gradients, as in prototype-augmentation methods \citep{zhu2021pass}, where the class-incremental cost of
Section~\ref{sec:cil} applies. The most widely used
libraries avoid the trigger with their defaults: Mammoth uses no decay, Avalanche's multi-head classifier keeps
inactive heads at \texttt{None} on PyTorch~$\ge$2.0, and PyCIL trains class-incrementally. Shipping coupled decay
does not prove that a paper's reported runs used it, so we treat these cases as evidence that the trigger occurs in
practice, not as an estimate of how often published results are affected.

\section{Recommendations}
\label{sec:recs}

Use \texttt{AdamW} or SGD rather than \texttt{Adam(weight\_decay=$\lambda$)}; PyTorch's AdamW multiplies
$\lambda$ by the learning rate, so values around 0.01--0.1 are typical. In our image experiments AdamW caused no
extra forgetting; in CGLB it removed most but not all of the cost of decay, so on a new benchmark it is worth also
running without decay. Keep inactive parameters out of the optimiser's reach: use separate heads or exclude inactive
rows from the parameter group, and clear gradients with \texttt{set\_to\_none=True}, since a shared output layer
sliced per task gives every row a gradient tensor in every PyTorch version. This matters most for methods that
train only a head or a small set of parameters on a frozen pretrained backbone, where coupled decay erased old
heads at every $\lambda$ we tried. Report the optimiser in full, including whether its decay is coupled and whether
its state is reset between tasks. Report linear-probe accuracy alongside head accuracy, and, where checkpoints are
saved, accuracy with each task's head restored: together they separate head erasure, head--feature misfit and
feature loss. Test on long sequences, where the costs that depend on inactive parameters grow.

\section{Limitations}
\label{sec:limits}

Our image experiments use CIFAR-scale data: ResNet-18 trained from scratch, two small networks, and one pretrained
ViT-S/16, with $\lambda$ between $10^{-5}$ and $10^{-3}$ and three to ten seeds per configuration. We did not test
prompt-based or adapter methods directly; the frozen-backbone experiment covers their shared ingredient, a head
trained on fixed features, but not their own training loops. The class-incremental results cover ER only. The
pretrained results with the optimiser state kept rest on three seeds and do not exclude a small cost. In the
backbone, the masking test acts only at $\lambda=10^{-3}$ in ResNet-18, the remainder is a hypothesis based on
\citet{kosson2024rotational}, and why pre-erased future heads harm the backbone is open. In CGLB the cost is real
and large, but its mechanism is mostly not head erasure, and our explanation through small-gradient parameters is
untested; we studied one dataset and one backbone of that benchmark. The scan of other code describes shipped code,
not the runs behind each paper.

\section{Conclusion}
\label{sec:conclusion}

Coupled L2 regularisation in Adam inflates forgetting in continual learning. For parameters with zero or very small
gradients, Adam's normalisation turns the decay term into a step whose size is set by the learning rate, not by
$\lambda$; inactive classifier rows are erased within a task after an optimiser reset, and after a predictable delay
when the state is kept. Controlled interventions establish this mechanism for shared, task-sliced heads, from
scratch and with a pretrained transformer, where a frozen backbone loses almost all old-task accuracy at every
$\lambda$ we tried. A second route, decay on gradient-silent backbone parameters, is a candidate: at the largest $\lambda$
masking it removes about half of the extra feature loss, narrowly short of the criterion we fixed in advance, and
at smaller $\lambda$ little.

The cost is not confined to our setup. Across a benchmark, a hyperparameter search for each optimiser, class- and
task-incremental training and a pretrained backbone, coupled decay lowers accuracy against AdamW, and in a rerun of
CGLB with its own code it accounts for most of the forgetting the benchmark reports, there mostly through
parameters that do receive gradients. Optimiser semantics and inactive-parameter handling are therefore part of a
continual-learning protocol, and reporting decay type, optimiser-state handling, probe accuracy and restored-head
accuracy would make comparisons between methods more reliable.

The mechanism itself is not specific to continual learning. Any training procedure that leaves some parameters
without gradient for long stretches, such as embeddings of rare tokens, experts that a router seldom selects, or
adapters of inactive tasks, gives coupled decay under Adam the same opportunity. We have not tested these settings,
and expect the cost there to depend, as here, on how long the parameters stay silent and on what the optimiser
remembers of their gradients.

\section*{Declaration of competing interest}
The author declares that they have no known competing financial interests or personal relationships that could
have appeared to influence the work reported in this paper.

\section*{Data availability}
The code, environment files, per-run result files, the CGLB rerun and the repository scan are available at
\url{https://github.com/MotazSabri/coupled-decay}; the version used for this article is release \texttt{v1.0}. A single command
regenerates every number and table in this article and its supplement from the result files.

\section*{Supplementary material}
Supplementary material for this article (remarks on Proposition~\ref{prop:silent}, reproducibility, full
protocols, statistics, and all configurations of every experiment) is provided as a separate file.

\appendix
\section{Proof of Proposition~\ref{prop:silent}}
\label{app:prop}

\emph{Signs and range.} By (C1), $|g_s|<\lambda|w_s|$, so $\tilde g_s=g_s+\lambda w_s$ has the sign $\sigma$ of $w_s$,
which is constant on $W$, and $(1-\delta)\lambda|w_s|\le|\tilde g_s|\le(1+\delta)\lambda|w_s|$. With (C2), every
$|\tilde g_s|$, $s\in W$, lies in $[a,\kappa a]$ with $a=(1-\delta)\lambda\min_W|w_s|$.

\emph{Unrolling.} Applying Eq.~\eqref{eq:adam} $K$ times, and using
$\sum_{j<K}(1-\beta_1)\beta_1^{\,j}=1-\beta_1^{K}$ and the analogous identity for $\beta_2$,
\[
m_t=\beta_1^{K}m_{t-K}+(1-\beta_1^{K})\,\sigma M,\qquad v_t=\beta_2^{K}v_{t-K}+(1-\beta_2^{K})\,V .
\]
Hence $v_t=(1+h_2)(1-\beta_2^{K})V$, and if $h_1<1$ then $m_t$ has sign $\sigma$ and
$(1-h_1)(1-\beta_1^{K})M\le|m_t|\le(1+h_1)(1-\beta_1^{K})M$.

\emph{Ratio.} $M$ is a convex combination of values in $[a,\kappa a]$, and $V$ of values in $[a^2,\kappa^2a^2]$, so
$M/\sqrt V\in[\kappa^{-1},\kappa]$. With $\hat m_t=m_t/(1-\beta_1^{\,t})$ and $\hat v_t=v_t/(1-\beta_2^{\,t})$,
\[
\frac{|\hat m_t|}{\sqrt{\hat v_t}}=B\,\frac{M}{\sqrt V}\,\frac{1\pm h_1}{\sqrt{1+h_2}},\qquad
R_t=\frac{|\hat m_t|}{\sqrt{\hat v_t}+\epsilon}=\frac{|\hat m_t|}{\sqrt{\hat v_t}}\cdot\frac{\sqrt{\hat v_t}}{\sqrt{\hat v_t}+\epsilon},
\]
where $1\pm h_1$ stands for a value in $[1-h_1,1+h_1]$. The lower bound of (a) follows; the upper bound follows
because the last factor is at most one. The sign of $\Delta w_t=-\eta\,\hat m_t/(\sqrt{\hat v_t}+\epsilon)$ is $-\sigma$.

\emph{Part (b).} With $t=K$ and zero initial moments, $B=1$ and $h_1=h_2=0$. If moreover $g_s=0$ and $\epsilon=0$,
let $(w^{(1)}_s,m^{(1)}_s,v^{(1)}_s)$ be the trajectory for $\lambda=1$ from the same initial weight $w_{t-K+1}$
and $m_0=v_0=0$. By induction over $s\in W$: if $w_s=w^{(1)}_s$, $m_{s-1}=\lambda m^{(1)}_{s-1}$ and
$v_{s-1}=\lambda^2v^{(1)}_{s-1}$, then $\tilde g_s=\lambda w_s=\lambda w^{(1)}_s$, so $m_s=\lambda m^{(1)}_s$ and
$v_s=\lambda^2v^{(1)}_s$; the bias corrections do not involve $\lambda$, so $\hat m_s/\sqrt{\hat v_s}=\hat
m^{(1)}_s/\sqrt{\hat v^{(1)}_s}$ and $w_{s+1}=w^{(1)}_{s+1}$. With $\epsilon>0$ the same scaling gives
$\hat m_s/(\sqrt{\hat v_s}+\epsilon)=\hat m^{(1)}_s/(\sqrt{\hat v^{(1)}_s}+\epsilon/\lambda)$, so $\lambda$ enters only
through $\epsilon/\lambda$. \hfill$\square$

\paragraph{Onset when the state is kept} Suppose an element received task gradients of typical size $g_{\rm old}$
until step $t_0$ and is silent with $\delta=0$ afterwards, and let $s=t-t_0$. Take $t$ large, so that $B\approx1$,
and $s\gg1/(1-\beta_1)$, so that the first moment has forgotten the old gradients and $\hat m_t\approx\lambda w_t$.
While $\beta_2^{\,s}g_{\rm old}^2\gg(\lambda w_t)^2$, $\sqrt{\hat v_t}\approx\beta_2^{s/2}g_{\rm old}$ and the step is
approximately $\eta\lambda|w_t|/(g_{\rm old}\beta_2^{s/2})$. For an element held at fixed magnitude this grows by a
factor $e$ every $2/(1-\beta_2)$ steps and would reach $\eta$ after
$s^\star\approx\ln\bigl(g_{\rm old}^2/(\lambda w)^2\bigr)/(1-\beta_2)$ steps. Because the step is proportional to
$|w_t|$, the element instead follows, at constant $\eta$ and in continuous approximation,
$\mathrm{d}\ln|w|/\mathrm{d}s=-(\eta\lambda/g_{\rm old})\,e^{(1-\beta_2)s/2}$, so
\begin{gather*}
\ln\frac{|w_{t_0+s}|}{|w_{t_0}|}=-\frac{2\eta\lambda}{(1-\beta_2)\,g_{\rm old}}\Bigl(e^{(1-\beta_2)s/2}-1\Bigr),\\
s_{1/2}=\frac{2}{1-\beta_2}\ln\Bigl(1+\frac{(1-\beta_2)\,g_{\rm old}\ln2}{2\eta\lambda}\Bigr),
\end{gather*}
where $s_{1/2}$ is the step at which half the magnitude is lost; the element is essentially erased well before
$s^\star$, so its steps never reach $\eta$. For $\beta_2=0.999$, $\eta=10^{-3}$, $|w_{t_0}|=0.05$ and
$g_{\rm old}=1000\,\lambda|w_{t_0}|$, this gives $s^\star\approx14{,}000$ and $s_{1/2}\approx5{,}800$; a cosine
schedule, which lowers $\eta$, delays both.

\bibliographystyle{unsrtnat}
\bibliography{refs}

\end{document}


\maketitle
\noindent References of the form ``Section~3'' or ``Table~1'' without the prefix S point to the main text. Every
number below is generated from the released result files by the same script as the main text.

\section{Remarks on Proposition~\mref{prop:silent}}
\label{sup:prop}

The proof is in \mref{app:prop} of the main text. The conclusion $|\Delta w_t|\approx\eta$ therefore holds when four
quantities are small or close to one, and each corresponds to a condition that can fail.
\emph{Decay dominance} ($\delta\ll1$): exact for zero-tensor gradients; for backbone elements the bound loosens as
$\delta\to1$, so an element that only just meets $|g|<\lambda|w|$ need not take $\eta$-sized steps.
\emph{Forgotten history} ($h_1,h_2\ll1$): exact after an optimiser reset; when the state is kept, $h_2$ decays like
$\beta_2^{K}$ from a value set by the element's old task gradients, which delays the regime by thousands of steps
(Section~\mref{sec:state}). \emph{Bias correction} ($B\approx1$): $B=1$ after a reset, and $B\to1$ once both $t$
and $K$ are large compared with $1/(1-\beta_2)$; when the state is kept and $K$ is shorter than that, $B>1$, but
then $h_2$ is usually large and the step is still below $\eta$. \emph{Numerical $\epsilon$}: under (C1) and (C2),
$\sqrt{\hat v_t}\ge\sqrt{(1-\beta_2^{K})/(1-\beta_2^{\,t})}\,(1-\delta)\lambda\min_W|w_s|$, so $\epsilon$ is negligible
while $\lambda|w|\gg\epsilon$; with PyTorch's $\epsilon=10^{-8}$ and $\lambda=10^{-4}$ this means
$|w|\gg10^{-4}$. Part~(b) is the exact form of the statement that the erasure rate is set by $\eta$ rather than by
$\lambda$: with zero gradients and fresh state, Adam's normalisation removes $\lambda$ entirely, and with $\epsilon>0$
it re-enters only through $\epsilon/(\lambda|w|)$.

\paragraph{Behaviour near zero} Condition (C2) fails as the element approaches zero. The second-moment estimate
then still reflects the larger values $(\lambda w_s)^2$ of the preceding $\sim1/(1-\beta_2)$ steps, while the first
moment tracks the current one, so $R_t$ falls below one roughly in proportion to $|w_t|$ divided by the root mean
square of its recent values. The element then approaches zero geometrically, with damped changes of sign, rather
than at a constant rate. ``About $\eta$ per step'' therefore describes the bulk of the shrinkage, not its tail, and
since Adam's per-step move never exceeds a small multiple of $\eta_s$ \citep[Sec.~2.1]{kingma2015adam}, the total
displacement over an interval is at most a small constant times $\sum_s\eta_s$, a bound that does not involve
$\lambda$. As an example, a 180-step task with a cosine schedule from $\eta=10^{-3}$ has
$\sum_s\eta_s\approx0.09$, while PyTorch's default initialisation bounds the elements of a 512-input linear layer
by $1/\sqrt{512}\approx0.044$. Whether an
element is fully erased within an interval depends on its magnitude relative to this learning-rate budget. If
instead $\lambda|w|$ falls below $\epsilon$ while the element is still large, the update becomes
$\Delta w\approx-\eta\hat m/\epsilon\approx-(\eta\lambda/\epsilon)\,w$: geometric shrinkage like coupled SGD with
learning rate $\eta/\epsilon$, so $\lambda$ matters again, but the rate is still $1/\epsilon$ times larger than
AdamW's $\eta\lambda$. With $\epsilon=10^{-8}$ this regime requires $\lambda\lesssim10^{-8}/|w|$, well below the
values we and the audited repositories use.

\paragraph{The contrast with SGD and AdamW} Under AdamW the decay part of the update shrinks every element
that the optimiser updates by the factor $1-\eta\lambda$ per step. Under SGD with coupled decay and momentum $\mu$
the decay term enters the momentum buffer along with the gradient, so it is not an independent per-step factor;
for a silent element it still acts as a linear contraction of the pair (weight, buffer) whose rate, about
$\eta\lambda/(1-\mu)$ per step once the buffer has settled, is the same for every element and proportional to
$\lambda$. In both cases a silent element loses a fraction of its value of order $\lambda\sum_s\eta_s$ (times
$1/(1-\mu)$ for SGD) over an interval, uniformly across elements, which preserves the direction of a weight vector
and hence, for a linear head, its argmax. Both optimisers, like Adam, skip parameters whose gradient is
\texttt{None} and decay those whose gradient is a zero tensor (next paragraph). The asymmetry between Adam + L2 and the other two is the subject of
this paper. In continual learning, three kinds of parameter are silent for long periods: the output rows of tasks
other than the current one, when they receive a zero-tensor gradient ($\delta=0$); backbone parameters whose
gradient the current task leaves small; and, partially, any element whose task gradient is small relative to
$\lambda|w|$.

\section{Reproducibility}
\label{app:repro}

\paragraph{One code version, one environment} Every image result in the paper (E10, E12, E13, E14 and E16) was
produced by the released code under PyTorch 2.8.0 with CUDA 12.8 and cuDNN 9.10, with deterministic kernels
(\texttt{torch.use\_deterministic\_algorithms}, deterministic cuDNN, \texttt{CUBLAS\_WORKSPACE\_CONFIG}), on one
NVIDIA RTX PRO 4500 Blackwell GPU. Each result file records its PyTorch version and determinism setting (those of E10, E12, E13 and E16 also
the CUDA and cuDNN versions and the GPU), and the file list of the code release gives every file's checksum. Every comparison in the paper is therefore between runs of the same code in
the same environment, paired by seed.

\paragraph{Bit-for-bit reruns} Runs are exactly reproducible in this environment. Before the final run, 605 of the
benchmark cells (E13) and all E10 and E16 runs had already been computed with the same code; the final run
reproduced each of them bit-for-bit. The reproduction environment is registered in the repository (\texttt{environment/environment.yml}).

\paragraph{CGLB} The CGLB rerun uses CGLB's code (commit \texttt{0c72c93}). The only
changes to CGLB are two API updates required by the newer DGL, a renamed message function (\texttt{copy\_src} to
\texttt{copy\_u}) and an alias for the renamed \texttt{NodeDataLoader}, given as a patch in the code release; an
optimiser shim outside CGLB
selects the four settings of Table~\mref{tab:cglb}; we checked that the 35 task graphs CGLB builds are identical to
those of the original release, and the end-of-run accuracy matrices our decomposition recomputes from the saved
models match those CGLB reports in every run.

\section{Protocol details}
\label{app:protocol}
\paragraph{Networks} \emph{LayeredNet}: four Conv--BatchNorm--ReLU blocks with 32, 64, 128 and 256 channels
($3\times3$ kernels), max-pooling after the first three blocks and global average pooling after the last, no
skip connections, and a linear classifier on the 256-dimensional features. \emph{HybridNet}: three double-conv
blocks (32, 64, 128 channels, each followed by max-pooling) produce a $4\times4$ grid of 128-dimensional tokens,
followed by two residual Transformer blocks (4 heads, dropout 0.1) and a linear classifier on the mean token.
\emph{ResNet-18}: the standard CIFAR variant ($3\times3$ stem, no initial max-pool), 512-dimensional features.

\paragraph{EWC strength (E13)} EWC's strength enters at two points, for two different purposes.
\emph{(i) The common setting of Table~\mref{tab:benchmark}.} The optimiser comparison uses one value,
$\lambda_{\rm EWC}=100$, fixed before that comparison and the same for every optimiser, so that the optimiser is the
only thing that changes between columns. \emph{(ii) Re-tuning for each optimiser (Section~\mref{sec:ewc} of the main
text, Table~\ref{tab:ewc}).} To test whether the coupled cost of EWC depends on that common choice, we then chose
$\lambda_{\rm EWC}$ separately for Adam without decay, Adam + L2 and AdamW, per seed on a held-out 10\% of each
task's training data; it chose \pn{e13ewc/adaml21e-4/chosen} for all three, and at that strength the coupled cost
disappears.

\paragraph{Two-phase splits} LayeredNet: CIFAR-10 animals (bird, cat, deer, dog, frog, horse; chance 16.7\%)
then vehicles (airplane, automobile, ship, truck). HybridNet: CIFAR-10 classes 0--4 then 5--9 (chance 20\%).
ResNet-18: CIFAR-100 classes 0--49 then 50--99 (chance 2\%).

\paragraph{Training (E10, E12)} Phase~1 runs 25 epochs and Phase~2 20 epochs, batch size 128, cosine schedule
within each phase, augmentation as in E13. Phase~1 uses the optimiser the original scripts used: Adam + L2
($\eta=10^{-3}$, $\lambda=10^{-4}$) for LayeredNet and HybridNet and SGD ($\eta=0.05$, momentum 0.9,
$\lambda=10^{-4}$) for ResNet-18, except in the same-optimiser E12 runs, where Phase~1 uses Adam + L2 with the
Phase-2 $\lambda$. Phase~2 builds a new optimiser: Adam variants and AdamW with $\eta=10^{-3}$, SGD with
$\eta=0.05$. E10 crosses optimiser (Adam + L2, AdamW, SGD) $\times$ $\lambda\in\{0,10^{-4},5\times10^{-4}\}$
$\times$ head layout (shared, separate with \texttt{set\_to\_none=True}, separate with
\texttt{set\_to\_none=False}); 5 seeds (3 for some separate-head cells). E12 uses separate heads with
\texttt{set\_to\_none=True}; 5 seeds.

\paragraph{Silence and importance (E12)} An element is \emph{silent} at a step if its task gradient satisfies
$|g|<c\,\lambda|w|$ with $c=1$; the masked and silent-only optimisers apply this test element-wise at every step.
For unit-level summaries (output rows of convolutional and linear layers, BatchNorm scales and shifts), a unit's
silence over Phase~2 is $\mathrm{rms}(g)/(\lambda_{\rm ref}\,\mathrm{rms}(w_{\rm start}))$ with
$\lambda_{\rm ref}=5\times10^{-4}$, so that Adam without decay can be scored on the same scale; a unit is silent
if this ratio is below 1. A unit is \emph{important for Phase~1} if its diagonal Fisher information on Phase~1
(20 batches) is in the top quartile within its tensor. Feature loss is measured with the same logistic-regression
probe as in E13, fit on Phase-1 training features of the deepest layer and scored on the Phase-1 test set.

\paragraph{Pretrained transformer (E14)} ViT-S/16 from \texttt{timm} \citep{wightman2019timm}
(model \texttt{vit\_small\_}\allowbreak\texttt{patch16\_224}; ImageNet-21k pretraining with ImageNet-1k fine-tuning
\citep{dosovitskiy2021vit,steiner2022augreg}), inputs resized to $224\times224$, a new linear head over 100
classes sliced per task as in E13, 10 tasks, a new optimiser per task unless stated, and a cosine schedule within
each task. Full fine-tuning: 3 epochs per task, batch size 64, bf16 autocast, $\eta=10^{-4}$ for the Adam variants
and AdamW. Frozen backbone: the CLS features of un-augmented images are computed once and cached, and only the head
is trained, 10 epochs per task, batch size 128, $\eta=10^{-3}$ for the Adam variants and AdamW and $0.05$ for SGD.
Replay uses a buffer of 2{,}000 examples and replay batches of 32. The learning-rate selection and the decay sweep
are in \ref{app:vit}.

\paragraph{Kept-state onset (E16)} LayeredNet, Phase~1 as in E10 with Adam + L2 at the Phase-2 $\lambda$, then
\pn{e16/layeredav/lam0.0001/keep/steps} Phase-2 steps at constant $\eta=10^{-3}$ (60 epochs) on the second split, either
continuing the Phase-1 optimiser (\emph{keep}) or with a new one (\emph{reset}). Every old-row element is logged
every 25 steps. Its predicted half-life is Eq.~(\mref{eq:halflife}) with $g_{\rm old}$ the square root of its
bias-corrected second moment at the switch; elements whose magnitude halves within the first 100 steps
(\pn{e16/layeredav/lam0.0001/keep/transient}\% at $\lambda=10^{-4}$) violate the derivation's assumption that the
first moment has forgotten Phase~1 and are excluded from the comparison.

\section{Statistics}
\label{app:stats}
Cells report the mean $\pm$ standard deviation over seeds; each table states $n$ and
per-seed values are in \ref{app:seeds}. A paired comparison reports the mean difference over common seeds,
its 95\% $t$-interval, and the number of seeds in which the first configuration is better. These answer three
different questions, and we keep them apart in the text. \emph{Direction}: is the sign the same in every seed? Even
then, with three seeds a consistent sign arises by chance with probability $2\cdot2^{-3}=1/4$ under a symmetric null,
with five seeds $1/16$, and with ten $1/512$. \emph{Size}: the mean difference, our estimate of the effect.
\emph{Evidence of a non-zero effect}: the 95\% interval excludes zero. With 2 or 4 degrees of freedom the
$t$ multiplier is 4.30 or 2.78, so intervals from three or five seeds are wide. We write that an experiment
\emph{shows} an effect only when its interval excludes zero, and otherwise describe a consistent direction and an
estimate. Table~\ref{tab:evidence} lists the seed counts.

\paragraph{Primary and exploratory comparisons} We treat three comparisons as primary:
the 20-task Split CIFAR-100 contrast of \texttt{Adam(weight\_decay=1e-4)} against AdamW with $\lambda=0.05$ for ER
and LwF with a shared head (ten seeds); the head interventions of Section~\mref{sec:head} (restoring erased rows,
re-initialising rows at task start) at fixed optimiser and $\lambda$; and, for published code, the CGLB contrast of
its default decay against none. Everything else (the decay sweep, the learning-rate sweep, sequence length,
optimiser state, class-incremental learning, Split CIFAR-10, the backbone masking test and the rank correlation)
is exploratory: it characterises when and how much the effect appears, and we did not correct its intervals for
multiple comparisons.

\begin{table}[H]
\centering
\caption{Seeds per experiment and the kind of statistical statement each supports. \emph{Paired CI}: 95\%
$t$-interval of the paired difference over common seeds.}
\label{tab:evidence}
\scriptsize\setlength{\tabcolsep}{4pt}
\begin{tabular}{lcl}
\toprule
Experiment & Seeds & Statistical support \\
\midrule
Headline ER and LwF comparison (Tables~\mref{tab:benchmark}, \ref{tab:seeds}) & 10 & paired CI, narrow \\
Main benchmark, other methods and optimisers (Table~\mref{tab:benchmark}) & 5 & paired CI \\
Learning-rate sweep (Table~\ref{tab:lr}) & 5 per lr & paired CI at best lr \\
Sequence length (5 and 10 tasks) & 5 & paired CI \\
Optimiser state kept; class-incremental ER (Tables~\mref{tab:state}, \mref{tab:cil}) & 10 & paired CI \\
Re-initialisation with state kept & 5 & paired CI \\
EWC strength (Table~\ref{tab:ewc}) & 3--5 & paired CI at chosen strength \\
Split CIFAR-10 & 3 & paired CI, wide; direction \\
Two-phase head erasure, E10 (Table~\mref{tab:e10}) & 5 & paired CI of restoration gain \\
Silent-weight test, E12 (Table~\ref{tab:e12}) & 5 & paired CI \\
Pretrained ViT, E14 (Table~\mref{tab:vit}) & 3--10 & paired CI \\
Kept-state onset, E16 (Table~\mref{tab:e16}) & \pn{e16/layeredav/lam0.0001/keep/n} & per-element prediction \\
CGLB rerun (Table~\mref{tab:cglb}) & 5 & paired CI \\
\bottomrule
\end{tabular}
\end{table}

\section{Sequence length and EWC strength}
\label{app:length}
Table~\ref{tab:length} supports Section~\mref{sec:length} of the main text, and Table~\ref{tab:ewc} its Section~\mref{sec:ewc}.

\begin{table}[H]
\centering
\caption{Coupled minus decoupled decay (Adam + L2 minus AdamW 0.05, points) as the task sequence grows:
the first 5, 10 or all 20 tasks of Split CIFAR-100, shared head, 5 seeds per cell (10 for ER and LwF on
20 tasks).}
\label{tab:length}
\small
\gentab{tab_length.tex}
\end{table}

\begin{table}[H]
\centering
\caption{EWC strength re-tuned for each optimiser (step (ii) in Section~\ref{app:protocol}): 20-task Split
CIFAR-100, shared head, final accuracy (\%) for four values of $\lambda_{\rm EWC}$; 3 seeds per cell (5 at
$\lambda_{\rm EWC}=100$, the common setting of main-text Table~\mref{tab:benchmark}). Held-out training data choose
$\lambda_{\rm EWC}=1000$ for all three optimisers.}
\label{tab:ewc}
\small\setlength{\tabcolsep}{4pt}
\gentab{tab_ewc.tex}
\end{table}

\section{Learning-rate sweep}
\label{app:lr}
Table~\ref{tab:lr} gives every learning rate behind Section~\mref{sec:lr} of the main text.

\begin{table}[H]
\centering
\caption{Learning-rate sweep, 20-task Split CIFAR-100, shared head (final accuracy, \%; 5 seeds per lr). Best lr
chosen on held-out training data.}
\label{tab:lr}
\small\setlength{\tabcolsep}{3pt}
\gentab{tab_lr.tex}
\end{table}

\section{Class-incremental recency bias}
\label{app:cilbias}
Table~\ref{tab:cilbias} supports the recency-bias argument of Section~\mref{sec:cil} of the main text.

\begin{table}[H]
\centering
\caption{Recency bias in class-incremental ER (10-task Split CIFAR-100, shared head, \pn{e13/cifar100-10t-cil/er/adaml21e-4/shared/n} seeds, \%). Corrections
are applied to the final classifier only: weight aligning rescales the newest task's rows (and biases) to the mean
norm of the older rows; unit-norm rows also drop the biases. Newest-task share: fraction of test predictions in the
last task's classes (10\% if unbiased). Norm ratio: mean norm of the newest task's rows over that of older rows.
Because the newest rows are already smaller than the old ones, weight aligning enlarges them and lowers accuracy
for every optimiser.}
\label{tab:cilbias}
\scriptsize\setlength{\tabcolsep}{3pt}
\gentab{tab_cilbias.tex}
\end{table}

\section{Per-seed results}
\label{app:seeds}
Table~\ref{tab:seeds} lists every seed behind the headline comparison, so that each paired difference can be checked.

\begin{table}[H]
\centering
\caption{Final accuracy per seed, 20-task Split CIFAR-100, shared head (\%, seeds in increasing order).}
\label{tab:seeds}
\scriptsize
\gentab{tab_seeds.tex}
\end{table}

\section{Head erasure: all configurations}
\label{app:e10}
Table~\ref{tab:e10all} extends main-text Table~\mref{tab:e10} to every configuration that was run.

\begin{table}[H]
\centering
\caption{Two-phase protocol (E10), every Phase-2 optimiser, decay and head layout. Columns as in
Table~\mref{tab:e10}. HybridNet and LayeredNet here; ResNet-18 on the next page.}
\label{tab:e10all}
\etenpart{tab_e10_a.tex}
\end{table}

\begin{table}[H]
\centering
\addtocounter{table}{-1}
\caption{(continued) ResNet-18 on CIFAR-100 (50 + 50 classes).}
\etenpart{tab_e10_b.tex}
\end{table}

\section{Split CIFAR-10}
\label{app:cifar10}

\begin{table}[H]
\centering
\caption{5-task Split CIFAR-10, ResNet-18, task-incremental, shared head, 3 seeds (\%).}
\small\setlength{\tabcolsep}{4pt}
\gentab{tab_cifar10.tex}
\end{table}

\section{Silent-weight test: all configurations}
\label{app:e12}
\begin{table}[H]
\centering
\caption{Silent-weight test (E12): deepest-layer feature loss after Phase~2 (points of Phase-1 probe accuracy,
lower is better; mean $\pm$ s.d.\ over seeds). Rows: network, Phase-1 optimiser and its $\lambda$; $\lambda$:
Phase-2 decay. \emph{masked}: Adam + L2 with decay removed on elements with $|g|<\lambda|w|$; \emph{silent-only}:
decay applied only to those elements. \emph{Gap closed}: (Adam + L2 $-$ masked) / (Adam + L2 $-$ AdamW 0.05).
Dashes: not run in that configuration.}
\label{tab:e12}
\scriptsize\setlength{\tabcolsep}{3pt}
\gentab{tab_e12.tex}
\end{table}

Table~\ref{tab:e12} lists every E12 configuration that was run. Per-layer feature loss, CKA between Phase-1 and
Phase-2 features, the per-epoch fraction of silent elements and the binned BatchNorm-scale ratios by silence are
in the result files (\texttt{e12\_silent\_erasure}).

\section{CGLB rerun settings}
\label{app:cglb}
We ran CGLB's node-classification pipeline on CoraFull-CL in the task-incremental scenario (GCN, 35 tasks of two
classes, no inter-task edges, full-graph training) with its default hyper-parameters (learning rate 0.005,
200 epochs per task, one Adam optimiser for the run). CGLB seeds its random generators once per invocation, so
repeats within one invocation are not independent; we instead launched one invocation per seed (seeds 1--5) for
each of the four optimiser settings, which makes the five runs independent and lets every comparison pair runs by
seed. The settings are selected by a shim that replaces only the optimiser constructor: the default
(\texttt{Adam}, decay $5\times10^{-4}$), no decay, \texttt{AdamW} with $\lambda=0.05$, and the default with the
decay term zeroed on elements whose gradient is exactly zero at that step. For the decomposition we load the model
saved after each task, evaluate every earlier task with the final output rows, with that task's rows copied back
from its own checkpoint, and with a logistic-regression probe fit on the final features of that task's training
nodes.

\section{Pretrained transformer: sweeps}
\label{app:vit}
\begin{table}[H]
\centering
\caption{Pretrained ViT-S/16 (E14), 10-task Split CIFAR-100, shared head: final task-incremental accuracy (\%) across
decay strengths and learning rates. Frozen rows: only the head is trained.}
\label{tab:vitsweep}
\scriptsize\setlength{\tabcolsep}{3pt}
\gentab{tab_vit_sweep.tex}
\end{table}

\section{Scan of public code}
\label{app:audit}
We fixed the sample before inspecting any repository: every GitHub repository linked as code in
the Awesome-Incremental-Learning list \citep{xialeiliu_awesome_incremental_learning}, plus well-known baselines
not on it (\pn{audit/total} repositories, \pn{audit/analysable} with analysable code). A static pass over Python
files, notebooks, argument parsers, configuration files and launch scripts flagged \pn{audit/flagged} repositories
that build \texttt{torch.optim.Adam} with a non-zero or unresolved decay. Adam variants whose decay is decoupled
(Keras, TensorFlow, Flax, Optax \texttt{adamw}) do not count. Reading the flagged training code, coupled decay is
used in \pn{audit/confirmed} repositories: \pn{audit/confirmedmain} with $\lambda\ge10^{-4}$ in main or baseline
training, \pn{audit/confirmedsmall} with smaller values and \pn{audit/confirmedaux} only in an auxiliary module.
For the \pn{audit/confirmedmain}, we checked which parameters the decay reaches: in \pn{audit/level/C} it includes
output rows of earlier tasks that receive zero-tensor gradients (the conditions for head erasure; as the CGLB rerun
shows, what that costs depends on the rest of the training loop), in \pn{audit/level/A} only parameters with real
gradients, and in \pn{audit/level/unresolved} the code did not show which logits each loss covers.

\paragraph{Supplementary Data~1} The accompanying spreadsheet lists every sampled repository with its paper
and the outcome of each stage: whether its code could be analysed, the label of the static pass with the
optimisers and decay values it found, whether it was flagged, the verdict after reading the training code, the
decay value and where it is set, and the level above. A second sheet gives, for each repository confirmed at
$\lambda\ge10^{-4}$, the commit inspected and the evidence for its level, and a summary sheet recomputes every
count in this section from the two data sheets. The verdicts describe the code each repository ships at the
inspected commit, not the runs behind its paper. The same data, with the scripts of the static pass, are in the code
release (\texttt{tools/audit}).
\bibliographystyle{unsrtnat}
\bibliography{refs}